%% file: main.tex
\ifx\XeTeXrevision\undefined\pdfoutput=1\fi
\newif\ifarxiv
\ifdefined\standalonebook
  \arxivfalse
\else
  \arxivtrue
\fi
\documentclass[twoside,11pt]{article}
\PassOptionsToPackage{numbers,sort&compress}{natbib}
\usepackage{amsmath,amssymb,amsthm,mathtools,bm}
\usepackage{booktabs,array}
\usepackage{graphicx}
\usepackage{enumitem}
\usepackage{monograph}
\usepackage[colorlinks=true,linkcolor=mononavy,citecolor=mononavy,urlcolor=mononavy,pdftitle={Jet Geometry and Ratchet Flow: A Scale-Native Analysis of Neural Networks},pdfauthor={Takuo Hamaguchi}]{hyperref}

\theoremstyle{monotheorem}
\newtheorem{theorem}{Theorem}[section]
\newtheorem{proposition}[theorem]{Proposition}
\newtheorem{lemma}[theorem]{Lemma}
\newtheorem{corollary}[theorem]{Corollary}
\theoremstyle{monodefinition}
\newtheorem{definition}[theorem]{Definition}
\theoremstyle{monoremark}
\newtheorem{remark}[theorem]{Remark}
\newtheorem{example}[theorem]{Example}

\DeclareMathOperator{\im}{im}
\DeclareMathOperator{\coker}{coker}
\DeclareMathOperator{\Sym}{Sym}
\DeclareMathOperator{\Skew}{Skew}
\DeclareMathOperator{\tr}{tr}

\MonographHeadings{Jet Geometry and Ratchet Flow}{Takuo Hamaguchi}
\ifdefined\externalauxdefs\externalauxdefs\fi

\begin{document}

% ============================================================================
% FRONT MATTER (Roman numerals)
% ============================================================================
\pagenumbering{roman}

\MonographTitlePage
  {}
  {Jet Geometry and Ratchet Flow}
  {A Scale-Native Analysis of Neural Networks}
  {T{\small\kern0.05em A\kern0.05em K\kern0.05em U\kern0.05em O}\ \ H{\small\kern0.05em A\kern0.05em M\kern0.05em A\kern0.05em G\kern0.05em U\kern0.05em C\kern0.05em H\kern0.05em I}}

\thispagestyle{empty}
\vspace*{\fill}
{\footnotesize\color{monoslate}\noindent
\copyright\ 2026 Takuo Hamaguchi.\\[8pt]
{\renewcommand{\arraystretch}{1.28}%
\begin{tabular}{@{}l@{\hspace{1.4em}}l@{}}
Correspondence & \href{mailto:takuo-hamaguchi@proof-mining.ai}{\texttt{takuo-hamaguchi@proof-mining.ai}} \\
Repository     & \href{https://github.com/grad13/jet-geometry-and-ratchet-flow}{\texttt{https://github.com/grad13/jet-geometry-and-ratchet-flow}} \\
License        & PDFs under CC~BY~4.0 $\cdot$ Lean~4 code under Apache-2.0 \\
Appendix~A     & Complete natural-language mathematical proofs for human readers \\
Appendix~B     & 1:1 Lean~4 correspondence ledger (reverse index in the code archive) \\
Theorems       & Every theorem in this monograph is machine-verified in Lean~4 (\texttt{0~sorry})
\end{tabular}}}
\clearpage

\begin{monopref}
What geometry do neural networks natively inhabit? Such a geometry should describe them exactly, without stumbling at singularities, and bear rich fruit in applications. Yet classical smooth manifolds break down at the outset across activation kinks and unit symmetries. How, then, do discrete training steps extract and propagate features across deep layers from blind randomness? Why do networks with far more parameters than data generalize rather than overfit? And why does the very same network memorize random labels effortlessly, yet generalize on structured data? Answering these questions as one phenomenon---\emph{where neural networks live}, \emph{how they act}, and \emph{why they generalize}---is the aim of this monograph.

In this monograph we provide a unified language for the answers behind these questions---for seen from the other side of the door, they were never separate at all. They appeared as distinct mysteries only for lack of a common description on the singular regions where neural networks natively live, across activation kinks and parameter redundancies where smooth manifold calculus and continuum limits lose sight of how training moves. To build that unified description, we first introduce \textbf{Jet Geometry}, which captures these singular regions accurately through finite differences; because it handles neuron redundancy directly rather than dividing by a degenerate metric, duplicate units cease to be an analytic nuisance and become localized wavelets that resolve structure in the data. On this foundation we define \textbf{Ratchet Flow}: the finite-step dynamics by which propagation across layers and updates across mini-batches filter out noise, accumulate coherent task signals irreversibly without slipping back into symmetry, and quiet down automatically once class margins open.

\textbf{Book~I} (\emph{Jet Geometry and Ratchet Flow}, Chapters~\ref{sec:intro}--\ref{sec:necessity-sufficiency}) develops this picture in full precision. By constructing the required mathematical tools one by one at finite width, depth, step size, and sample size, it explains \emph{where}, \emph{how}, and \emph{why} in turn: \emph{where} networks live is the discrete jet space of redundant fibers coupled to the multiscale geometry of the data (Chapters~\ref{sec:intro}--\ref{sec:scale-native-analysis} and Parts~I--II); \emph{how} they act is through irreversible finite-step Ratchet Flow across depth and mini-batches (Part~III); and \emph{why} they generalize is that this flow extracts shared structure and folds disconnected data pockets before noise is memorized, yielding direct test-error bounds along the learned trajectory, escaping the curse of dimensionality on structured tasks, and reverting to memorization when structure is absent (Part~IV). The mathematical tools built step by step along this path are then examined in their own right in Book~II.

\textbf{Book~II} (\emph{Scale-Native Analysis}, Chapters~\ref{sec:contagion-infinity}--\ref{sec:part5-scale-native-positioning}) organizes and establishes those tools as a standalone discipline over commutative rings, log-tropical spaces, and arbitrary linear ordered fields. Rather than bounding finite-step and kink effects away as discretization errors around a smooth limit, it captures them as exact algebraic laws---discrete cochain groups for kink-crossing and batch ordering, linear-inequality polytopes for valid operating windows of width, depth, and learning rate, and rational triangular matrix invariants for irreversible cone compression---showing that the mechanisms driving deep learning live natively in discrete algebra and vanish only when continuum limits erase them, before Chapter~\ref{sec:conclusion} synthesizes the volume as a whole.
\end{monopref}

\clearpage
\thispagestyle{monographplain}
\setcounter{tocdepth}{2}
\tableofcontents

\input{chapters/frontmatter/notation_table}

% ============================================================================
% MAIN MATTER (Arabic numerals)
% ============================================================================
\clearpage
\pagenumbering{arabic}

\MonographBook
  {Book I}
  {Jet Geometry and Ratchet Flow}
  {Finite-Scale Theory of Neural Generalization}

\input{chapters/ch01_introduction/index}

\input{chapters/ch01b_scale_native_analysis/index}

\MonographPart[%
  \PartChapterItem{sec:jet-algebra}{Discrete Jet Algebra}{Smoothness-free discrete second-jet composition, Carry group $T^{(2)}$, and Stage Ratchet}%
  \PartChapterItem{sec:singular-filtration}{Metric Birth}{Singular kernel filtration $K_1 \supseteq K_2 \supseteq K_2^{\mathrm{str}}$, $2/\eta$ curvature drift, and finite-stencil Schur rank birth}%
]
  {Part I}
  {Jet Geometry}
  {Where Neural Networks Live: Discrete Jet Algebra and Metric Birth}

\input{chapters/ch02_second_jet_algebra/index}

\input{chapters/ch03_singular_filtration/index}

\MonographPart[%
  \PartChapterItem{sec:ch1}{Dual Plancherel Frames}{Two-axis $(\Pi_s, \mathcal{Q}_r)$ stage--frequency resolution and Littlewood--Paley near-tight spectral frames}%
  \PartChapterItem{sec:ch2}{Jet Mother Wavelets}{Localized $\JM$ mother wavelets ($\JMk{2}$ sigmoids vs.\ $\JMk{3}$ ramps), redundancy tension, and shear dilution}%
  \PartChapterItem{sec:data-scaling}{Data Laplacians}{Tree-like data-DAG spectral gaps and subspace-restricted label bundling}%
]
  {Part II}
  {Data Laplacians and Nonlinear Harmonic Analysis}
  {Where Neural Networks Live: Dual Plancherel Frames, Jet Mother Wavelets, and Data Laplacians}

\input{chapters/ch06_dual_plancherel/index}

\input{chapters/ch07_mother_wavelets/index}

\input{chapters/ch09_data_laplacians/index}

\MonographPart[%
  \PartChapterItem{sec:ratchet-flow-semigroup}{Ratchet Flow}{Correlation-immune adjoint annihilation, sequential Schur heights, Grassmannian alignment, and shear-free Matrix AM--GM floors}%
  \PartChapterItem{sec:hyperbolic-coupled-chapter}{Cone Locking}{Irreversible $(1 - s^2)$ ratchet teeth, holonomy saddle escape, bilateral Loewner cones, and Bregman self-quenching}%
]
  {Part III}
  {Ratchet Flow}
  {How They Act: Primal--Dual Ratchet Composition, Matrix AM--GM, and Cone Locking}

\input{chapters/ch10_ratchet_semigroup/index}

\input{chapters/ch12_hyperbolic_coupled_alignment/index}

\MonographPart[%
  \PartChapterItem{sec:hinge-optimize}{Cross-Hessian Hinges}{Cross-Hessian valley coupling, three-layer spatial gating, and bare usable depth ceiling $L_{\max}$}%
  \PartChapterItem{sec:antilazy-ratchet-metric}{Space--Time Ratchet Closure}{Spatial $\JMk{k}$ morphisms, pullback ignition, autonomous multi-layer closure, unfrozen Ratchet co-evolution, and $2^P \to C$ multimodal folding}%
  \PartChapterItem{sec:ratchet-enclosure-chapter}{Ratchet Enclosure}{Arbitrary-Borel valley-Laplacian unseen test bounds, anisotropic filtering, and multimodal valley fusion}%
  \PartChapterItem{sec:dimensional-collapse}{Dimensional Collapse}{Ambient collapse, hierarchical Data-DAG staircase boundary vs.\ binary XOR trees, and spectral search locking}%
  \PartChapterItem{sec:necessity-sufficiency}{Sufficiency and Failure Witnesses}{Data Laplacians, Jet Mother Wavelets, and realistic initialization}%
]
  {Part IV}
  {Coherent Fitting and Ratchet~Enclosure}
  {Why They Generalize: Cross-Hessian Hinges, Space--Time Closure, Dimensional Collapse, and Scale-Native Generalization}

\input{chapters/ch14_cross_hessian_spectral_depth/index}

\input{chapters/ch15_spacetime_ratchet_closure/index}

\input{chapters/ch16_finite_ratchet_enclosure/index}

\input{chapters/ch16b_dimensional_collapse/index}

\input{chapters/ch17_necessity_sufficiency/index}

\MonographBook[%
  \PartChapterItem{sec:contagion-infinity}{Cochain Calculus and Carry--Holonomy Duality}{Step-$2$ Carry cochain group, Alexander--Whitney cup product, 1-cochain interval secants, abelianization kernel, Chen--Holonomy duality, and kink-crossing Carry}%
  \PartChapterItem{sec:finite-operating-windows}{Finite Operating Polytopes}{Log-tropical recession cones $\mathrm{rec}(P) = \ker A \cap \{C v \le 0\}$, Operating Window Triangle, boundary degenerations, and single-cutoff moduli}%
  \PartChapterItem{sec:part5-scale-native-positioning}{Scale-Native Analysis}{Ordered-field split-Borel $LDL^\top$ SOS certificates, rational Cayley $SO^+(1, 1, \mathbb{F})$ vs.\ $(1 - s^2)$ cone compression, $r \ge 2$ boundary, and three-tier stratification}%
]
  {Book II}
  {Scale-Native Analysis}
  {Cochain Carry, Borel Cones, and Operating Polytopes}

\input{chapters/ch18_limit_purged_calculus/index}

\input{chapters/ch18b_finite_operating_windows/index}
\input{chapters/ch18c_scale_native_positioning/index}

\MonographVolumeConclusion
\input{chapters/ch19_conclusion/index}

\ifarxiv
\MonographAppendix
\input{chapters/appendix_a_proofs/index}

\input{chapters/appendix_b_lean/index}

\fi

\clearpage
\thispagestyle{monographplain}
\phantomsection
\addcontentsline{toc}{section}{References}

\input{main.bbl}
\input{chapters/backmatter/subject_index}

\end{document}

%% file: chapters/frontmatter/notation_table.tex
% ============================================================================
% Notation and Symbol Conventions (3-page Frontmatter Reference Spread)
% Included from paper/main.tex immediately after \tableofcontents and before
% \clearpage \pagenumbering{arabic}, appearing in both paper.pdf and
% Jet-Geometry-and-Ratchet-Flow.pdf.
% Dependencies: packages already loaded in paper/main.tex
% (amsmath, amssymb, booktabs, array, enumitem, monograph).
% ============================================================================
{
\clearpage
\thispagestyle{monographplain}
\phantomsection
\addcontentsline{toc}{section}{Notation and Symbol Conventions}
\markboth{Notation and Symbol Conventions}{Notation and Symbol Conventions}
\vspace*{2pt}
\noindent{\normalfont\LARGE\bfseries\color{monoink}Notation and Symbol Conventions}\par
\vspace{5pt}
{\color{monoink}\hrule height 0.45pt}\par
\vspace{12pt}

{\small\linespread{1.15}\selectfont
\noindent Core symbols are grouped by monograph Part; cross-chapter symbol conventions ($\eta$, $W_0$, $L$, $\bar{v}$, $B$, $P_\perp$, $k$, and $D, M, r, s, F, p_U, p_V$) are disambiguated at the end.
\par\vspace{12pt}

\setlength{\tabcolsep}{5pt}
\renewcommand{\arraystretch}{1.22}
\noindent\begin{tabular}{@{}>{\raggedright\arraybackslash}p{0.25\textwidth}>{\raggedright\arraybackslash}p{0.53\textwidth}>{\raggedright\arraybackslash}p{0.17\textwidth}@{}}
\toprule
\textbf{Symbol} & \textbf{Meaning and Scope} & \textbf{Reference} \\
\midrule
\addlinespace[2pt]
\multicolumn{3}{@{}l}{\textbf{Part~I: Jet Geometry (Chapters~\ref{sec:jet-algebra}--\ref{sec:singular-filtration})}} \\
\addlinespace[5pt]
$\Phi_\theta$, $\ell$, $L = \ell \circ \Phi$ & Output, outer loss, composite loss \newline (fwd.-diff.\ $(J_h^{+,\mathcal{B}}, J_{h,2}^{\mathcal{B}}, J_{h,3}^{\mathcal{B}})$; $C^2/C^3$ Principle~2) & Def.~\ref{def:partA-partB}, \ref{def:singular-jet-filtration} \\
\addlinespace[5pt]
$\delta_u g, \delta^2_{u,v} g, \tilde{y}_{11}, S_f$ & Forward differences, virtual vertex, exact chord secant & Def.~\ref{def:discrete-fdb-secant} \\
\addlinespace[5pt]
$(T^{(2)}(\mathbb{R}^d), \star)$, $\mathbf{j}_2(a)$ & Half-adder $(a,A)\star(b,B)=(a+b,A+B+ab^\top)$, \newline lift $(a,\frac{1}{2}aa^\top)$ & Def.~\ref{def:half-adder-group} \\
\addlinespace[5pt]
$\Sym(M), \Skew(M)$ & Orthogonal Carry parts $\frac{1}{2}(M \pm M^\top)$ \newline ($\langle\Sym,\Skew\rangle_F = 0$) & Def.~\ref{def:half-adder-group} \\
\addlinespace[5pt]
$H_L = H_A + H_B$, $\mathrm{II}_{\mathrm{sing}}$ & Metric ($H_A$) / curvature ($H_B$); \newline Cokernel form $\pi_{C_1}\!\circ\!D^2\Phi|_{K_1\times K_1}$ & Thm.~\ref{thm:2-4} \\
\addlinespace[5pt]
$D_h\Phi, J_h^{\mathcal{B}}, \mathcal{Q}_{t,h}^{\mathcal{B}}, g_{A,h}^{\mathcal{B}}$ & Finite-$h$ secant, 2nd-jet, metric \newline (smooth $D^k\Phi$: Principle~2) & Def.~\ref{def:discrete-rank-birth} \\
\addlinespace[5pt]
$K_1 \supseteq K_2 \supseteq K_2^{\mathrm{str}}$, $I_1, C_1$ & Kernel filtration, $I_1 = \im D\Phi_0$, $C_1 = F/I_1$ & Def.~\ref{def:singular-jet-filtration} \\
\addlinespace[8pt]
\midrule
\addlinespace[4pt]
\multicolumn{3}{@{}l}{\textbf{Part~II: Data Laplacians and Nonlinear Harmonic Analysis (Chapters~\ref{sec:ch1}--\ref{sec:data-scaling})}} \\
\addlinespace[5pt]
$(\Pi_s, \mathcal{Q}_r)$, $U_s$, $E_{s,r}(g)$ & Band projectors ($P_{U_s}-P_{U_{s-1}}$), \newline $L^2(p)$ shells, spectrogram energy & Def.~\ref{def:dual-plancherel-frame} \\
\addlinespace[5pt]
$\JMk{k}$, $\JM$, $\JMk{k}^{\mathrm{qm}}(\varepsilon_{\mathrm{dip}})$, $\phi_+$ & $k$-Jet Mother-Wavelet class, dip $\varepsilon_{\mathrm{dip}}$, \newline $\Delta_h^{(k)}\sigma$, unit-kink $\JMk{3}$ ramp $\max(z, 0)$ & Def.~\ref{def:intro-jet-mother} \\
\addlinespace[5pt]
$L_\sigma, S_{\mathrm{active}}, \kappa_k,$ \newline $Z_{\mathrm{tail}}, \varphi_{\mathrm{tail}}$ & Lipschitz slope, active core, floor $\kappa_k > 0$, \newline tail cutoff $Z_{\mathrm{tail}}$, envelope $\varphi_{\mathrm{tail}}$ & Def.~\ref{def:intro-jet-mother} \\
\addlinespace[5pt]
$\tau_k(a), \Delta\tau_k(a), D$ & Redundancy tension $\sum a_j^2$, \newline excess $\tau_k - 1/k$, fiber variance & Def.~\ref{def:redundancy-tension}, \ref{def:fiber-mv-energy} \\
\addlinespace[5pt]
$L_{\mathrm{tree}}, \mathcal{E}_{\mathrm{DAG}}, Q_y L_{\mathrm{DAG}} Q_y$ & DAG Dirichlet forms, subspace restriction, \newline label bundle $V_y$, cut $r_0$ & Def.~\ref{def:tree-like-data-dag}, \newline Thm.~\ref{thm:10-5-bundling}(1)--(2) \\
\addlinespace[2pt]
\bottomrule
\end{tabular}

\clearpage
\thispagestyle{monographplain}
\vspace*{0pt}

\noindent\begin{tabular}{@{}>{\raggedright\arraybackslash}p{0.25\textwidth}>{\raggedright\arraybackslash}p{0.53\textwidth}>{\raggedright\arraybackslash}p{0.17\textwidth}@{}}
\toprule
\textbf{Symbol} & \textbf{Meaning and Scope} & \textbf{Reference} \\
\midrule
\addlinespace[2pt]
\multicolumn{3}{@{}l}{\textbf{Part~III: Ratchet Flow (Chapters~\ref{sec:ratchet-flow-semigroup}--\ref{sec:hyperbolic-coupled-chapter})}} \\
\addlinespace[5pt]
$\mathrm{RatchetState}(m,r), \mathcal{F}$ & State $(H_{\mathrm{coh}}, H_\perp, V, \mathcal{E}_\perp)$ ($V^\top H_\perp = 0$), \newline morphism $(W_0, \rho, \beta)$ & Def.~\ref{def:ratchet-metric-flow} \\
\addlinespace[5pt]
$G_\ell, D_\ell, F_\ell, \mathcal{A}_\ell, \rho_{\mathrm{align}}$ & Rank-$r$ Gram bundle ($C_\ell^\top C_\ell, V_\ell^\top V_\ell, V_\ell^\top C_\ell$), \newline $\det F_\ell$, alignment & Def.~\ref{def:ch14-grassmannian-bundle} \\
\addlinespace[5pt]
$\mathrm{IPR}_4, S_k(G), S_{F|C}(G),$ \newline $\widetilde{\mathcal{S}}_{\ell,\mathrm{coh}}, \succeq_{\mathrm{rel}}$ & Participation ratio, seq.\ Schur $S_k, S_{F|C}$, \newline flag-pullback, rel.\ Loewner & Def.~\ref{def:ch14-grassmannian-bundle}, \ref{def:ch10-sequential-schur} \\
\addlinespace[5pt]
$M_{\mathrm{cross}}, D_{\mathrm{LSE}}$ & Crossover margin, log-sum-exp Bregman divergence & Prop.~\ref{prop:ch13-simplex-crossover}, \newline Def.~\ref{def:bregman-margin-loss-class} \\
\addlinespace[8pt]
\midrule
\addlinespace[4pt]
\multicolumn{3}{@{}l}{\textbf{Part~IV: Coherent Fitting and Ratchet Enclosure (Chapters~\ref{sec:hinge-optimize}--\ref{sec:necessity-sufficiency})}} \\
\addlinespace[5pt]
$M_{\mathrm{GN}}, M_{\mathrm{mix}}, \Delta_U, \Delta_U^{\mathrm{eff}}, \lambda_{\mathrm{in}}$ & Cross-Hessian split $M$, \newline valley/Kronecker Laplacians, Poincar\'e const. & Def.~\ref{def:cross-hessian-valley} \\
\addlinespace[5pt]
$\rho_{\mathrm{dist}}, L_{\max}, p_V$ & Laplacian distortion ratio, \newline plain-stack depth ceiling, permeability & Def.~\ref{def:distortion-permeability} \\
\addlinespace[5pt]
$A_\ell = \mathcal{L}_\ell(\theta_\ell) + S_\ell^{\mathrm{fix}}, \mathcal{P}_\ell$ & \textup{(\textbf{M1})} stage operator, tangent projector $\mathcal{L}_\ell\mathcal{L}_\ell^*$, \newline bound $\kappa_{\mathrm{emb},\ell}$ & Sec.~\ref{sec:ratchet-autonomous-structural} \\
\addlinespace[5pt]
$\bar{S}_{\mathrm{sym}}, r_{\mathrm{act}}, w_{\min}, \bar{s}_{\mathrm{anchor}}$ & Scale-$h$ secant, anchor $z_2 = z_* + (r_{\mathrm{s}}+1)h$, \newline active radius, slope & Sec.~\ref{sec:ratchet-autonomous-structural} \\
\addlinespace[5pt]
$S_\ell^{\mathrm{neu}}, \rho_{\mathrm{out}}, \Omega_{\mathrm{good}}, m_*$ & Outlier set, good event, width threshold $m_*$, \newline Balanced Regime & Thm.~\ref{thm:hinge-fa-bn}, \newline Def.~\ref{def:ch15-balanced-ratchet-regime} \\
\addlinespace[5pt]
$\Pi_{\mathrm{val}}, U_{\mathrm{val}}, X_{\mathrm{val}}, \pi_{\min}, \lambda_{\mathrm{tr}}$ & $L^2(\mu)$ valley proj., $N^{-1/2}U_\mu$, contrast, Poincar\'e gap & Sec.~\ref{sec:ratchet-autonomous-structural} \\
\addlinespace[5pt]
$\bar{f}_\theta, \gamma_{\mathrm{margin}}, \mathcal{E}_{\mu,\nu}, \mathcal{R}_{\pi,\gamma}$ & Centered logits $P_C f_\theta$, margin, \newline Dirichlet energies, unseen test risk & Def.~\ref{def:ch14-valley-test-dirichlet}, \newline Thm.~\ref{thm:ch10-unseen-test-generalization} \\
\addlinespace[5pt]
$V_{c,a}, \mathcal{E}_{\mathrm{intra}}, M_{\mathrm{wc}}, \mathrm{SNR}_T^{-1}$ & Macro-valleys ($M_{\mathrm{val}} = C$), \newline intra-valley disp., $2\times 2$ filter & Def.~\ref{def:ch16-macro-valley-partition}, \newline Prop.~\ref{prop:ch16-wall2-eintra}, \ref{prop:ch16-snr-bridge} \\
\addlinespace[5pt]
$r_{\mathrm{contrast}}, r_{\mathrm{factor}}, M_{\mathrm{val}}, k_{\mathrm{par}}$ & Ranks ($r_{\mathrm{low}}$ on $U_{\mathrm{low}}$, $r_{\mathrm{out}}$), \newline factor dim., macro-valleys, parity & Ch.~\ref{sec:dimensional-collapse} \\
\addlinespace[5pt]
$D_{\mathrm{Lap}}(g)$ & Data-Laplacian Dirichlet index \newline $\mathcal{E}_W(g)/(\lambda_{\max}(L_W)E_2(g))$ & Thm.~\ref{thm:ch18-dlap-coherence-law} \\
\addlinespace[2pt]
\bottomrule
\end{tabular}

\clearpage
\thispagestyle{monographplain}
\vspace*{0pt}

\noindent\begin{tabular}{@{}>{\raggedright\arraybackslash}p{0.25\textwidth}>{\raggedright\arraybackslash}p{0.53\textwidth}>{\raggedright\arraybackslash}p{0.17\textwidth}@{}}
\toprule
\textbf{Symbol} & \textbf{Meaning and Scope} & \textbf{Reference} \\
\midrule
\addlinespace[2pt]
\multicolumn{3}{@{}l}{\textbf{Book~II: Scale-Native Analysis (Chapters~\ref{sec:contagion-infinity}--\ref{sec:part5-scale-native-positioning})}} \\
\addlinespace[5pt]
$C(g), A_{\mathrm{Levy}}(g), S_{\phi_+}, \Delta^2_\delta\phi_+$ & Cumulative Carry, Discrete L\'evy Area $\Skew(C(g))$, \newline unit-kink Carry & Props.~\ref{thm:5-3-levy}, \ref{thm:5-4-kink} \\
\addlinespace[5pt]
$u_i, G_\gamma, \beta_\gamma, \Delta_\gamma, P, \mathrm{rec}(P)$ & Log-tropical coordinates $u_i=\log x_i$, cycle gain/slack, \newline operating polytope and Farkas recession cone & Def.~\ref{def:log-polarity-graph}, \newline Rem.~\ref{rem:matrix-kernel-cut-cone} \\
\addlinespace[5pt]
$B(r,\mathbb{F}) = T(r)\ltimes U(r),$ \newline $g_{\mathrm{Cay}}(u), r(s), \mathcal{S}_{\mathrm{comp}}(\mathbb{F})$ & Split Borel group over ordered field $\mathbb{F}$, Cayley $SO^+(1,1,\mathbb{F})$, \newline $(1-s^2)$ causal cone compression semigroup & Thms.~\ref{thm:part5-borel-schur-sos}--\ref{thm:part5-cone-compression-semigroup} \\
\addlinespace[2pt]
\bottomrule
\end{tabular}

\vspace{16pt}
\noindent{\normalsize\bfseries\color{monoink}Cross-Chapter Symbol Disambiguations}\par
\vspace{4pt}
{\color{monoink}\hrule height 0.35pt}\par
\vspace{8pt}
\begin{enumerate}[label=\textup{(\arabic*)},leftmargin=2.1em,itemsep=6.5pt,topsep=2pt,parsep=0pt]
  \item \emph{$\eta$ (step size):} Throughout Books~I--II, $\eta > 0$ ($\eta_\ell, \tilde{\eta}_1, \tilde{\eta}_{\mathrm{hid}}, \tilde{\eta}_{\mathrm{out}}$) is the optimizer step size (distinct from Ch.~\ref{sec:ch3}'s high-freq.\ target $\eta_{\mathrm{high}}$ and Prop.~\ref{prop:ch16-wall2-eintra}'s cross-leak $\eta_{\mathrm{c}}$).
  \item \emph{$W_0$ (complement vs.\ carrier/first layer):} In Part~I, $E = W_0 \oplus K_1$ is a regular complement; in Part~III and Ch.~\ref{sec:antilazy-ratchet-metric}, $W_0 = A_{\ell+1}(0)$ is the fixed $t=0$ stage carrier (dense $W_{\ell+1}(0)$); in Ch.~\ref{sec:hinge-optimize} ($0$-based), $W_0$ is layer~$1$ ($W_1, A_1$ in Ch.~\ref{sec:antilazy-ratchet-metric}).
  \item \emph{$L$ (depth / loss / Laplacian / Schur):} Unscripted $L$ is depth ($D=L+1$; $L=k+2$ in Ch.~\ref{sec:antilazy-ratchet-metric}; ceiling $L_{\max}$, skip budget $C_{\mathrm{skip}}$), except Part~I's loss $L=\ell\circ\Phi$ ($\mathcal{L},\mathcal{L}_{\mathrm{CE}}$ later; $L_{\mathrm{CE},1}:=\log C+1$; not Ch.~\ref{sec:necessity-sufficiency}'s map $L_1$); $L_U, L_{\mathrm{tree}}$ are Laplacians; $L_\sigma, L_g$ Lipschitz; $L_0$ the unit-lower-triangular Schur factor ($A=L_0 D L_0^\top$).
  \item \emph{$\bar{v}$ vs.\ $v_{\mathrm{out}}$:} In Ch.~\ref{sec:ch3} (Def.~\ref{def:fiber-mv-energy}, Thm.~\ref{thm:3-5-redundant}), $v = \sum_j v_j$, $\bar{v} := v/k$, and scalar $v_{\mathrm{out}}$ ($v_j = a_j v_{\mathrm{out}}$; distinct from rows $v_{\mathrm{out},a}$ in Ch.~\ref{sec:antilazy-ratchet-metric}); elsewhere overbars denote sample means.
  \item \emph{Mini-batch size $B$:} Ch.~\ref{sec:antilazy-ratchet-metric} and App.~\ref{app:proofs} (Def.~\ref{def:ch14-lse-laplacian-base}(2), Lem.~\ref{thm:ch10-laplacian-minibatch-split}(2)) use $B = |\mathcal{B}_t|$ for deterministic without-replacement epoch partitions ($1 \le B < N$; distinct from feedback $B_{\mathrm{fb}}$, envelopes $B_h, B_\delta$, or widths $m, m_\ell$).
  \item \emph{$P_\perp$:} In Ch.~\ref{sec:coupling}, cokernel projector ($P_\perp|_{I_1} = 0$).
  \item \emph{$k$ (jet order vs.\ fiber vs.\ depth):} In $\JMk{k}$ ($k_* \ge 2$), wavelet difference order; in Ch.~\ref{sec:ch3}, fiber multiplicity ($k$; written $k_V$ in Ch.~\ref{sec:hinge-optimize}); in Chs.~\ref{sec:antilazy-ratchet-metric} and~\ref{sec:necessity-sufficiency}, depth index $L = k + 2$.
  \item \emph{Other shared letters ($D, M, r, s, F, p_U, p_V$):} $D$ denotes $L+1$, variance, $D_\ell$, $D_{\mathrm{Lap}}$, $D_{\mathrm{LSE}}$, or degree $D_{ii}$; $M$ denotes coupling, $M_{\mathrm{cross}}$, Cross-Hessian, $M_{\mathrm{val}}$, $M_{\mathrm{wc}}$, $M_{\mathrm{cap}}$, or $M_{\mathrm{mem}}$; $r$ denotes $\mathcal{Q}_r$, $r_0$, $r_{\mathrm{task}}$, $r_{\mathrm{contrast}}$, $r_{\mathrm{factor}}$, or cell scale $r_{\mathrm{cell}}$ (absent from $N_{\min}^{\mathrm{macro}}$; Chs.~\ref{sec:ratchet-enclosure-chapter}--\ref{sec:dimensional-collapse}); $s$ denotes $\Pi_s$, overlap, or sample index; $F$ denotes output space $F$, $F_\ell$, or $\|\cdot\|_F$; $p_U$ denotes valley prob.\ vector vs.\ patch mass (Ch.~\ref{sec:hinge-optimize}); $p_V$ denotes fiber signal permeability (Def.~\ref{def:distortion-permeability}(2)).
\end{enumerate}
}
}

%% file: chapters/ch01_introduction/index.tex
\section{Introduction}
\label{sec:intro}

A neural network is a composition of affine maps and simple nonlinearities trained by discrete steps from random initial weights. Written down as a formula, nothing in it is esoteric: every operation is elementary linear algebra coupled with a piecewise-linear kink or a bounded saturation curve. Yet the family of functions defined by these compositions behaves very differently from the smooth manifolds of fixed dimension for which differential geometry and classical asymptotic statistics were built. At activation kinks, pointwise derivatives fail to exist; where parallel units coincide or weights rescale across adjacent layers, the parameterization is redundant and its Jacobian drops rank. Classical theory removes these singularities by passing to a continuum limit---letting width grow to infinity, step size shrink to zero, or sample size outgrow a fixed parameter space. In doing so, it discards the finite differences through which training actually moves.

This monograph pursues two aims---one \emph{scientific} and one \emph{mathematical}---corresponding to its two books. In the course of studying neural networks, results of three kinds emerged together: engineering, scientific, and mathematical. Because the engineering results are too numerous for a single volume, they are set aside here so that we may present first the more fundamental scientific theory of how and why neural networks learn and generalize. The mathematical part is developed in order to state and prove that scientific theory accurately, without the distortions introduced by continuum approximations. Although the entire investigation remains centered on neural networks, the tools forged for that purpose are not restricted to them; organizing those tools in their own right in the second book both establishes their general scope and, we hope, serves as a clear guide to the first.

The first aim, carried out in \textbf{Book~I} (\emph{Jet Geometry and Ratchet Flow}), is the scientific one: to study neural networks in the finite-scale coordinates native to them, without passing to continuum limits. \emph{Jet Geometry} describes where the network lives: activation kinks and redundant units are treated not as singularities to be smoothed away, but as finite-difference coordinates that generate localized wavelets adapted to multiscale data. \emph{Ratchet Flow} describes how discrete updates act across depth and mini-batches: finite-step transitions cancel cross-step correlation interference, accumulate opened signal subspaces irreversibly while dividing out redundant weight rescalings, and quiet down automatically once class margins open. Coupled through the \emph{Data Laplacian}---which measures how coherently task labels vary over the input geometry---these two mechanisms yield direct generalization bounds along the learned trajectory without uniform capacity suprema.

The second aim, carried out in \textbf{Book~II} (\emph{Scale-Native Analysis}), is the mathematical one: to organize and establish the finite-scale mathematics underlying these proofs in its own right. Whereas classical analysis treats finite differences and kinks as discretization errors around a smooth limit, Book~II takes finite scale as primary. Over commutative rings, it develops an exact cochain calculus for higher-order differences, kink crossings, and the non-commutativity of sequential updates; in log-scale space, it formulates valid operating regimes of width, depth, and step size as convex polytopes whose boundary rays recover classical continuum limits as degenerate walls; and over arbitrary linear ordered fields, it characterizes irreversible cone compression through rational triangular matrix invariants without limits or completeness axioms.

A brief word on terminology will help orient the reader before we begin. Several terms in this volume come directly from classical mathematics---such as \emph{jets}, \emph{holonomy}, \emph{cochains}, and \emph{Borel} triangular subgroups---even though they appear infrequently in the deep learning literature; each is defined self-containedly when first needed and used in its standard mathematical sense. Alongside them appear terms introduced specifically for this theory, such as \emph{Ratchet Flow} (the discrete ratchet mechanism), \emph{Mean Elevation}, \emph{Coherent Fitting}, and \emph{Ratchet Enclosure}. These new names were not coined for ornament, nor from any taste for jargon, but emerged of necessity in the course of searching for the theory itself. Describing finite-scale phenomena in vocabulary shaped for smooth manifolds, infinitesimal limits, or uniform convergence repeatedly imported continuum assumptions that blurred what was happening: new wine requires new wineskins if confusion is to be avoided. Throughout that search, we have sought to honor our predecessors by retaining classical names wherever classical hypotheses genuinely hold and anchoring new ones transparently in the traditions on which they build.

With this foundation in place, three empirical questions that have long divided the theory of deep learning can be stated and resolved as parts of one problem. First, why do discrete updates extract and propagate coherent features across deep layers even though all layers move together from initialization and immediately become coupled? Second, why do heavily overparameterized networks generalize to unseen inputs in regimes where uniform bounds over the full hypothesis space say nothing? Third, why does the same network and training rule fit randomly shuffled labels to zero training error, yet learn generalizable structure rather than noise whenever the data carry structure? In the coordinates developed here, these are not separate mysteries requiring separate assumptions: \emph{Ratchet Flow} cancels inter-layer and inter-step correlation interference algebraically without independence assumptions, \emph{Ratchet Enclosure} bounds unseen test error directly along the learned cone rather than taking a supremum over all parameters, and the \emph{Data Laplacian} switches dimensional collapse on when task labels vary coherently across the data and switches it off when labels are random. We begin in Section~\ref{sec:intro-jet} with the simplest concrete instance of this geometry: two identical hidden units splitting apart by a finite step.

\input{chapters/ch01_introduction/s01_concrete_network_unit_symmetry}
\input{chapters/ch01_introduction/s02_why_smooth_manifold_geometry_continuum}
\input{chapters/ch01_introduction/s03_ratchet_flow_mean_elevation_random}
\input{chapters/ch01_introduction/s04_model_training_premises}
\input{chapters/ch01_introduction/s05_chapter_by_chapter_roadmap_monograph}
\input{chapters/ch01_introduction/s06_geometric_positioning_epistemic_tiers}

%% file: chapters/ch01_introduction/s01_concrete_network_unit_symmetry.tex
\subsection{A Concrete Network and Unit Symmetry}
\label{sec:intro-jet}

Why does a multilayer neural network, initialized with unstructured random weights and trained by finite-step mini-batch cross-entropy descent at step size $\eta > 0$, learn shared task structure stage by stage well before memorizing private sample noise? Across standard convolutional, residual, normalized, and attention stacks, this stagewise progression---\emph{coherent fitting} \cite{hamaguchi2026coherent}---emerges without explicit regularizers or hand-crafted basis functions.

To see why standard differential calculus struggles to describe this process, inspect the simplest concrete operation inside a hidden layer. Consider a block of $k$ interchangeable parallel units mapping an input $x \in \mathbb{R}^d$ to a scalar contribution
\begin{equation}
\label{eq:intro-concrete-block}
f_\theta(x) \;=\; \sum_{j=1}^{k} a_j\,\sigma\bigl(\langle w_j, x\rangle + b_j\bigr),
\end{equation}
where $\sigma : \mathbb{R} \to \mathbb{R}$ is a nonlinear activation such as $\tanh$ or $\mathrm{ReLU}$. Suppose two twin units ($k = 2$, $a_1 = a_2 = \tfrac{1}{2}a$) currently share a common coarse orientation and threshold, $w_1 = w_2 = w$ and $b_1 = b_2 = b$, so together they compute the single-unit ridge $a\,\sigma(\langle w, x\rangle + b)$. Two distinctions run through the entire book. First, the network's functional complexity is governed not merely by computational depth $L$, but by its current expansion stage (\emph{dan} \cite{hamaguchi2026coherent}): how many independent unit groups have split out of unit-duplication symmetry across parallel fibers. Second, comparing two networks requires stating explicitly whether equality holds in parameter values ($\theta_1 = \theta_2$), in represented functions ($f_{\theta_1} = f_{\theta_2}$), or in distance to a lower-stage symmetry subspace.

Now ask how training refines that shared coarse unit into two distinct features. Perturb the twin weight vectors symmetrically in opposite directions,
\[
  w_1 \;=\; w + \delta,
  \qquad
  w_2 \;=\; w - \delta,
\]
holding $a_1 = a_2 = \tfrac{1}{2}a$ and $z := \langle w, x\rangle + b$ fixed. For any first-order linear differential $D\sigma_z$ of $\sigma$ at a smooth point $z$, the two opposite variations cancel identically:
\begin{equation}
\label{eq:intro-first-chain}
\tfrac{1}{2}a\,D\sigma_z\langle +\delta, x\rangle \;+\; \tfrac{1}{2}a\,D\sigma_z\langle -\delta, x\rangle \;=\; 0.
\end{equation}
To any purely first-order linearization of the network map $\Phi : \Theta \to \mathcal{F}$, the antisymmetric split $u = (+\delta, -\delta)$ lies in the nullspace $\ker D\Phi_\theta$. At first order, nothing has moved. At finite step scale, however, the actual change in the represented function is an exact centered second difference,
\begin{equation}
\label{eq:intro-chain}
f_{\theta + u}(x) - f_\theta(x)
\;=\;
\tfrac{1}{2}a\Bigl[\sigma\bigl(z + \langle \delta, x\rangle\bigr) - 2\sigma(z) + \sigma\bigl(z - \langle \delta, x\rangle\bigr)\Bigr].
\end{equation}
Instead of cancelling, the opposite perturbations square in sign and add constructively. Splitting a redundant unit pair differentiates $\sigma$ in finite differences. A single ridge $\sigma(\langle w, x\rangle + b)$ never decays along its level sets, and grows unboundedly on the positive ray for unbounded $\JMk{3}$ ramps. Yet its second difference concentrates around the active transition band $|z| \lesssim |\langle \delta, x\rangle|$. Unit splitting thus carves a localized wave packet out of a global ridge to absorb residual structure that the coarse stage missed.

That elementary calculation contains the central thesis of this monograph. A practical neural network is not an inhabitant of a smooth, constant-rank Euclidean manifold that occasionally stumbles onto singularities. Instead, \emph{a neural network lives natively in discrete Jet Geometry}, where redundant unit fibers break symmetry through finite-difference jets and non-commuting mini-batch steps at finite step size $\eta > 0$. By the same token, heuristic $h \to 0$ pointwise subgradient conventions at non-smooth kinks ($\mathbf{1}_{0 > 0} := 0$) are continuum-limit artifacts that discard finite-spread transition structure; our training premise~\textup{(\textbf{T2})} therefore formulates backward transport natively via finite-interval $1$-cochain secants $\bar{S}_{\mathrm{sym},\sigma,h_{\mathrm{back}}}$, which coincide identically with pointwise gates $\mathbf{1}_{z > 0}$ on kink-free linear cones while resolving measure-zero kink paralysis and micro-dips across finite transition bands. Before mapping out the volume chapter by chapter, we examine why smooth-manifold optimization and continuum limits go blind to~\eqref{eq:intro-chain}. We then trace how finite-step updates elevate coherent features out of random initialization, and state the four premises governing the theory.

%% file: chapters/ch01_introduction/s02_why_smooth_manifold_geometry_continuum.tex
\subsection{Where Smooth Geometry Goes Blind}
\label{sec:intro-history}
\label{sec:intro-discarded}

If unit splitting appears already in the two-neuron difference~\eqref{eq:intro-chain}, why do standard differential-geometric optimization and asymptotic learning theory fail to see it?

Consider any composite training objective $L(\theta) = \ell(\Phi(\theta))$, where $\Phi : \Theta \to \mathcal{F}$ maps parameters to network predictions and $\ell : \mathcal{F} \to \mathbb{R}$ evaluates the task loss. Taking the second variation of $\ell \circ \Phi$ along a parameter perturbation $u \in \Theta$ splits the loss curvature into two pieces with opposite geometric roles:
\begin{equation}
\label{eq:intro-factorization}
D^2_\theta L(u, u) \;=\; \underbrace{D^2_\Phi \ell\bigl(D\Phi_\theta u,\; D\Phi_\theta u\bigr)}_{\text{Part~A: tangent Fisher metric}} \;+\; \underbrace{D_\Phi \ell\bigl(D^2_\theta \Phi(u, u)\bigr)}_{\text{Part~B: architectural second jet}}.
\end{equation}
Part~A pulls the outer loss curvature $D^2_\Phi\ell$ back onto parameter space through the first-order Jacobian $D\Phi_\theta$: it measures positive-semidefinite restoring curvature along functional directions that are \emph{already open} in the tangent image $\im D\Phi_\theta$. Part~B pairs the unresolved task error $D_\Phi\ell$ directly against the network's own second-order bending $D^2_\theta\Phi(u, u)$.

In classical Riemannian geometry \cite{riemann1854,ricci-levicivita1900,levicivita1916nozione} and regular information geometry \cite{rao1945information,amari1985differential,doi:10.1162/089976698300017746,amari2000methods}, Part~B is systematically discarded in favor of Part~A. On a smooth manifold of fixed dimension, a nonlinear coordinate change $\theta = \psi(\tilde{\theta})$ merely relabels points. Whenever the gradient $D_\theta L$ is nonzero, bending the chart shifts Part~B by $D_\theta L(D^2\psi)$, so raw second derivatives depend on coordinates. Classical geometry cures that chart dependence by inverting the metric tensor $G(\theta)$ (Part~A) to build an affine connection that subtracts the chart shift.

On an overparameterized neural network, however, $\Phi$ is not a coordinate relabeling. It is the representation map itself, and retaining Part~A alone hits three structural walls:
\begin{enumerate}[label=\textup{(\arabic*)},leftmargin=2.2em,itemsep=2pt]
  \item \emph{Blindness along symmetry splits.} Every antisymmetric split $u = (+\delta, -\delta)$ of redundant units lies in $\ker D\Phi_\theta$, where $D\Phi_\theta u = 0$ forces Part~A $= 0$ identically. Gauss--Newton and regular Fisher metrics see zero curvature along the exact directions that create new features.
  \item \emph{The Gauge-versus-Singularity Dilemma.} Interlayer Dinh rescalings $(\alpha W_1, \alpha^{-1} W_2)$ \cite{arXiv:1703.04933}, softmax shifts, Borel shears, and unit permutations meet singular strata where $\ker D\Phi_\theta \neq 0$ \cite{fukumizu-amari-2000,watanabe2009algebraic,arXiv:1208.6338,simsek2021geometry}. Omitting metric division leaves Euclidean curvatures fragile under rescaling, whereas global Fisher inversion $G_F^{-1}$ \cite{doi:10.1162/089976698300017746} explodes on $\ker D\Phi_\theta$, Tikhonov damping $(G_F + \lambda I)^{-1}$ breaks scale invariance, and the pseudoinverse $G_F^+$ diverges as $t^{-2}$ across rank jumps.
  \item \emph{Nondifferentiable kinks.} Piecewise-linear activations concentrate all second-order bending at kinks where $C^\infty$ local Taylor expansions fail to exist.
\end{enumerate}

Remarkably, the coordinate-dependence objection against Part~B disappears at the exact moment a stage transition occurs. When descent within the open stage saturates what $\im D\Phi_\theta$ can explain, the parameter gradient $D_\theta L = D_\Phi\ell \circ D\Phi_\theta$ vanishes even though the task residual $D_\Phi\ell$ remains nonzero outside $\im D\Phi_\theta$. At $D_\theta L = 0$, the chart shift $D_\theta L(D^2\psi)$ vanishes identically without needing any inverse metric. Part~B on $\ker D\Phi_\theta$ thereby becomes the chart-invariant kernel-fiber second-order escape tensor (Chapter~\ref{sec:jet-algebra}). Keeping Part~A and Part~B together then drives an irreversible two-stroke \emph{Stage Ratchet}. During \emph{Ascent} (\emph{Jet Carry}) on a saturated coarse plateau ($D_\theta L = 0$, $D_\Phi\ell \neq 0$), Part~A vanishes on $\ker D\Phi_\theta$ while negative Part~B curvature ($D_\Phi\ell(D^2_\theta\Phi(u,u)) < 0$) amplifies antisymmetric unit splits out of symmetry, birthing new signal $F(t) = t V_2$ directly in the singular numerator. During \emph{Lock} (\emph{Ratchet Promotion}), the newly opened direction enters $\im D\Phi_\theta$ and absorbs its residual band; Part~B then shuts off while strict outer loss convexity switches Part~A $> 0$ on, locking the mode positive-definite against re-collapse and promoting it into the safe denominator $G_{CC}^{-1}$ of the next stage.

This two-stroke promotion closes the \emph{Jet--Schur--Ratchet safe-denominator cascade}. For any already-locked coarse frame $C$ ($G_{CC} = C^\top C \succ 0$) paired with a newly birthing fine block $F$ and Gram matrix $G = [C, F]^\top [C, F]$, the block-Schur quotient $S_{F|C}(G) := G_{FF} - G_{FC} G_{CC}^{-1} G_{CF}$ obeys
\begin{equation*}
S_{F|C}(G') \;=\; A_F^\top S_{F|C}(G)\,A_F
\qquad\text{under}\quad
[C, F] \;\mapsto\; [C A_C,\; C M_{CF} + F A_F]
\end{equation*}
for every invertible upstream gauge matrix $A_C$, arbitrary coarse-to-fine Borel shear $M_{CF}$, and fine transfer $A_F$. Evaluated in four rational operations using only the safe inverse $G_{CC}^{-1}$, $S_{F|C}$ divides out all upstream Dinh scales $A_C$ and lower-triangular Borel shears $M_{CF}$ identically. Along a newly emerging mode $F(t) = t V_2$ ($A_C = I$, $M_{CF} = 0$, $A_F = t I$), it grows as the smooth quadratic $S_{F|C}(G(t)) = t^2 S_{F|C}([C, V_2]^\top [C, V_2])$ across $t = 0$ instead of diverging like $G_F^+ \sim t^{-2}$ (Chapters~\ref{sec:coupling} and~\ref{sec:ratchet-flow-semigroup}).

Passing to idealized continuum limits blinds the theory just as severely as discarding Part~B. Taking width $m \to \infty$ in the neural tangent kernel regime freezes $D\Phi_\theta$ at initialization so Part~B never fires. Taking step size $\eta \to 0$ into continuous-time gradient flow discards $O(\eta^2)$ quadratic increments relative to $O(\eta)$ drift. That projection erases both the symmetric second-difference carry that rectifies unit splits and the antisymmetric commutator $[T_{B_1}, T_{B_2}]$ of sequential mini-batch steps that destabilizes symmetric saddles. Replacing infinitesimal derivatives with exact finite-difference parallelogram identities \cite{faa-di-bruno1855,ehresmann1951} keeps the entire geometry exact across kinks and smooth activations alike in elementary linear algebra.

%% file: chapters/ch01_introduction/s03_ratchet_flow_mean_elevation_random.tex
\subsection{Ratchet Flow and Mean Elevation}
\label{sec:intro-meeting}
\label{sec:intro-four-act}

Exact twin units ($w_1 = w_2$) clarify what happens at a symmetry plateau, yet practical training starts far from an exact weight tie. At $t = 0$, unstructured zero-mean initialization scatters neuron weights independently across all directions. Almost all initial energy sits in incoherent unit-to-unit variance, while coherent task alignment starts near zero. How does unregularized, projection-free mini-batch SGD extract clean coarse features first without waiting for weight decay or noise diffusion to erase that scatter?

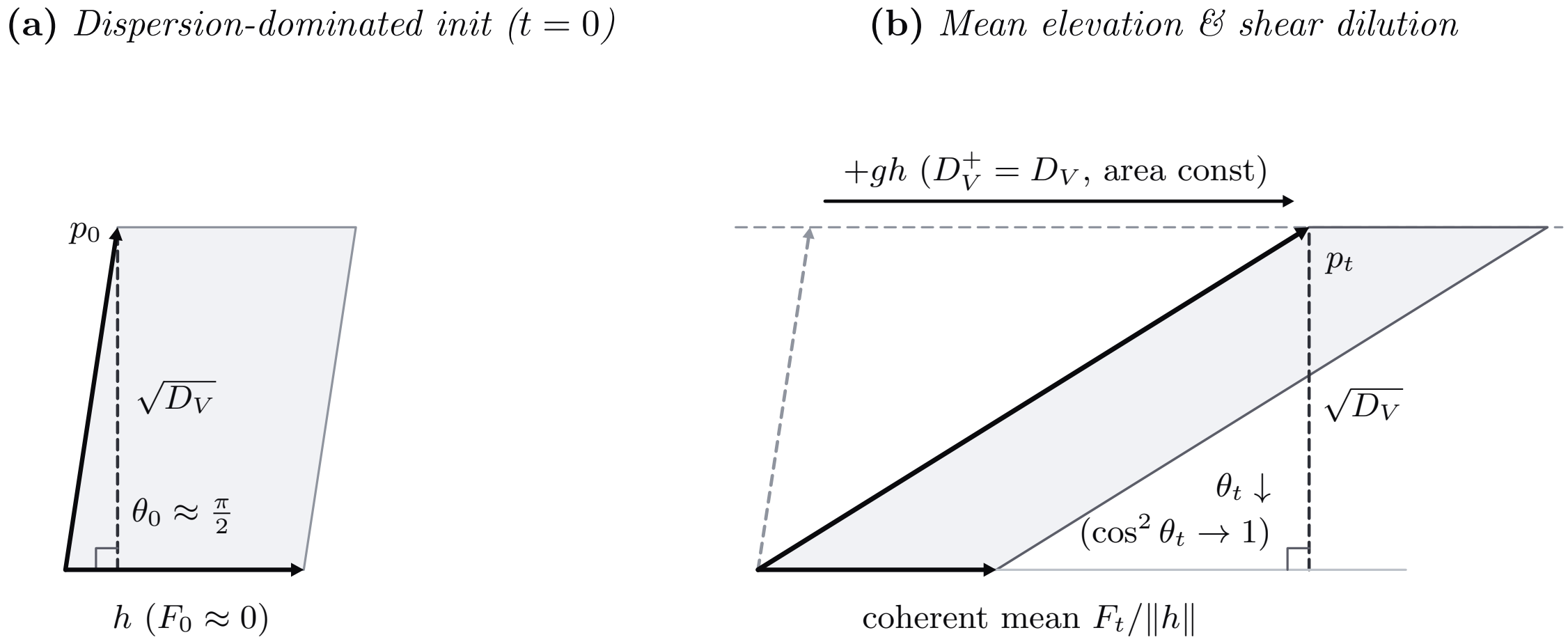
\begin{figure}[ht]
\centering
\resizebox{\textwidth}{!}{\input{figures/fig14_mv_ratchet.tex}}
\caption{Mean elevation under Ratchet Flow: \textbf{(a)}~at random initialization ($t = 0$), coherent alignment $F_0 = \langle h, p_0\rangle \approx 0$ and sensitivity energy sits almost entirely in perpendicular unit-to-unit dispersion $D_V$ ($\theta_0 \approx \pi/2$); \textbf{(b)}~valley-coherent updates act as area-preserving shears $+g h$ ($D_V^+ = D_V$) that elevate the coherent mean $F_t / \|h\|$ and drive $\cos^2\theta_t$ monotonically toward $1$ without requiring prior denoising of $D_V$.}
\label{fig:mv-ratchet}
\end{figure}

The mechanism is \emph{Ratchet Flow} acting through \emph{mean elevation} on the orthogonal mean--variance decomposition (Figure~\ref{fig:mv-ratchet}). At any hidden interface of width $m$, pair a nonzero forward activation vector $h \in \mathbb{R}^m \setminus \{0\}$ with the backward sensitivity vector $p_t \in \mathbb{R}^m$. Decompose $p_t$ orthogonally into its coherent component $F_t := \langle h, p_t\rangle$ along $h$ and its perpendicular dispersion $D_V := \|p_t\|_2^2 - F_t^2 / \|h\|_2^2$. Whenever samples from a shared data valley push consistently along $h$, their updates add constructively to $F_t$ while leaving the perpendicular height $\sqrt{D_V}$ untouched. Geometrically, coherent updates act as an \emph{area-preserving shear} (Figure~\ref{fig:mv-ratchet}(b)). Rather than shrinking $D_V$, training shears $F_t$ horizontally past $\sqrt{D_V}$, tilting the alignment angle $\theta_t$ toward zero (elevating $\cos^2\theta_t$ monotonically via $(1 - s^2)$ contraction) and diluting relative dispersion passively.

For mean elevation to favor shared structure over memorization, parameter updates must sense smooth task valleys even though SGD sees only unordered mini-batches $(x_i, y_i)$ and never queries a data graph. Abstracted on its own linear-algebraic terms, \emph{Ratchet Flow} forms a standalone discrete compositional algebra on primal--dual matrix pairs (Part~III, Chapters~\ref{sec:ratchet-flow-semigroup}--\ref{sec:bilateral-bregman-chapter}). Its adjoint annihilation eliminates cross-step correlation without probabilistic independence or Leave-One-Out shadow networks. In a neural network, taking finite input differences of the per-sample parameter gradient across neighboring examples---the \emph{Cross-Hessian} (Chapter~\ref{sec:hinge-optimize})---couples redundant parameter directions directly to low-frequency eigenmodes of the Data Laplacian across both smooth saturating and piecewise-linear kinked activations (Parts~II and~IV). Spatial layer propagation ($\ell \mapsto \ell + 1$) and simultaneous SGD steps ($t \mapsto t + 1$) thus emerge as two instances of the same compositional Ratchet Flow.

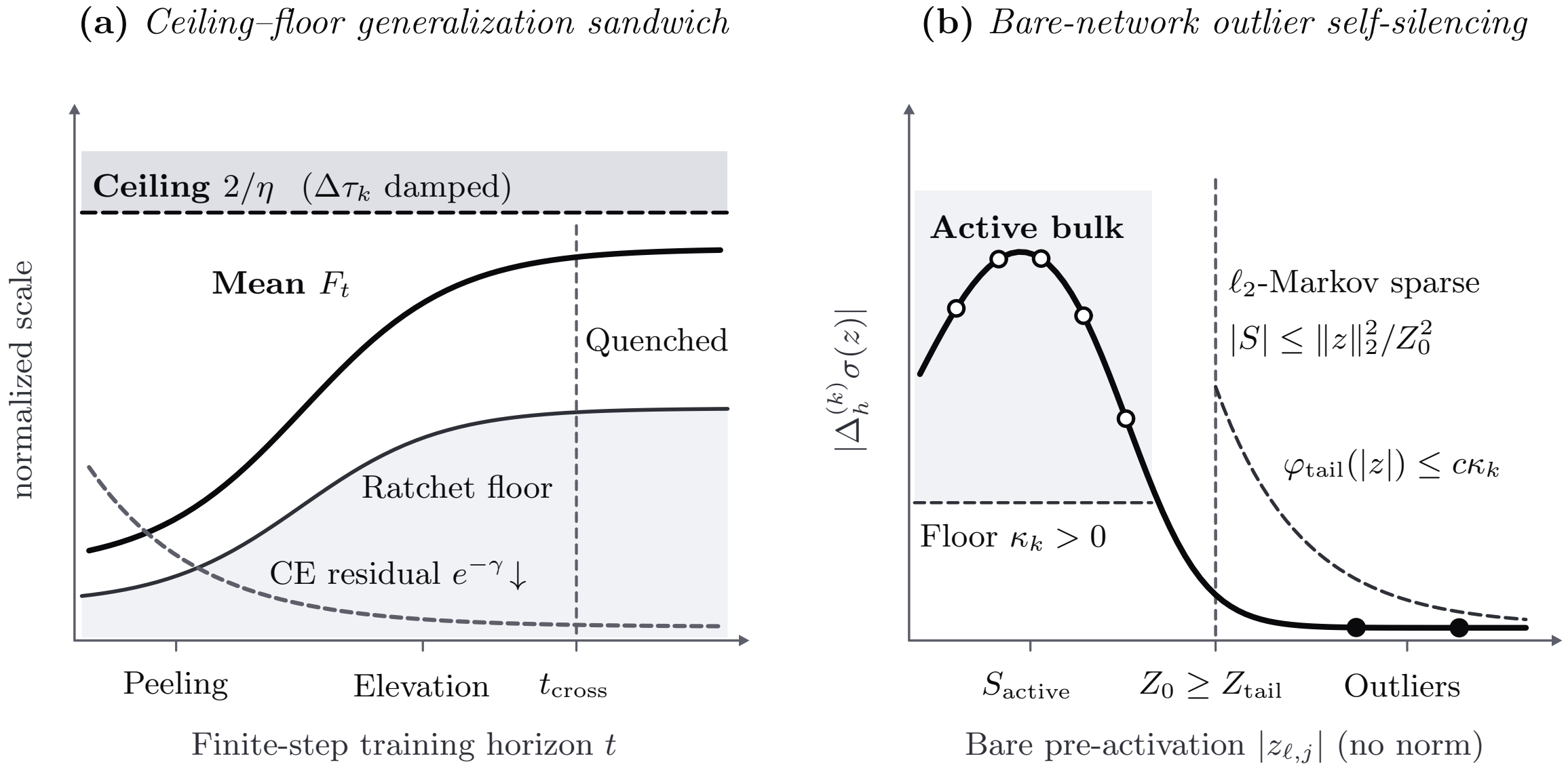
\begin{figure}[ht]
\centering
\resizebox{\textwidth}{!}{\input{figures/fig20_ceiling_floor_sandwich.tex}}
\caption{Bare-network generalization without normalization layers: \textbf{(a)}~inside the Ceiling--Floor Sandwich, finite-step stability $2/\eta$ damps excess unit-allocation tension $\Delta\tau_k$ from above while Ratchet Flow elevates coherent signal $F_t$ from below and exponential cross-entropy decay $e^{-\gamma}$ quenches clean gradients past $M_{\mathrm{cross}}$; \textbf{(b)}~across an unnormalized hidden stage $z_\ell = A_\ell h_{\ell-1} + b_\ell$, $\ell_2$-Markov sparsity keeps the active bulk above floor $\kappa_k > 0$ while two-sided jet-mother tail localization $\varphi_{\mathrm{tail}}(|z|) \le \varphi_{\mathrm{tail}}(Z_{\mathrm{cut}})$ ($|z| \ge Z_{\mathrm{cut}} \ge Z_{\mathrm{tail}}$) silences sparse pre-activation outlier $k$-jets $\Delta_h^{(k)}\sigma$ automatically.}
\label{fig:ceiling-floor-sandwich}
\end{figure}

This coupling governs bare redundant multistage networks directly, without nonlinear data-dependent normalization layers such as BatchNorm, LayerNorm, or RMSNorm. Whereas root-mean-square normalization layers break down under $\pm\Theta(\sqrt{m})$ coordinate spikes (Theorem~\ref{thm:ch10-wavelet-rms-spike-immunity}\textup{(3)}), bare trainable biases absorb constant activation offsets $\sigma \mapsto \sigma + C_0$ dynamically (Section~\ref{sec:ratchet-autonomous-structural}). Simultaneous multi-layer training therefore organizes itself inside a self-stabilizing \emph{Ceiling--Floor Sandwich} (Figure~\ref{fig:ceiling-floor-sandwich}) built from three coupled mechanisms.

\paragraph{Simultaneous pullback ignition and space--time Ratchet alignment.}
At $t = 0$, pulling class residuals backward through the initial upper stage carrier $W_0 := A_{\ell+1}(0)$ defines a positive-definite feedback frame that ignites coherent elevation across all stages simultaneously. At every step $t \ge 1$, projecting representations onto this frame enforces linear adjoint annihilation $V^\top(W_0 H_\perp) = 0$ between the dual pullback frame $V$ and the orthogonal dispersion block $H_\perp$. Across multi-stage sheared chains, pulling downstream shear directions back along the initial carriers extends this cancellation to $V_{L+1}^\top(W_L \cdots W_\ell) H_{\ell,\perp} = 0$ across depth (Theorem~\ref{thm:ch10-adjoint-annihilation}). Inter-layer correlation interference thus cancels algebraically along the shared pullback frame, powering unfrozen bilateral-cone Ratchet closure (Main Theorem~I, Theorem~\ref{thm:ch15-unfrozen-euler-ratchet}) alongside deterministic general-$(N, C)$ depth-$L$ epoch-partition closure across monotone and non-monotone $\JMk{k}^{\mathrm{qm}}$ activations (Theorem~\ref{thm:ch10-autonomous-m2-cesgd}) in Chapter~\ref{sec:antilazy-ratchet-metric}.

\paragraph{Upper stability ceiling and bare outlier self-silencing.}
From above, the finite-step stability ceiling $2/\eta$ damps uneven unit-allocation spikes across redundant fibers. Even on an unnormalized hidden stage $z_\ell = A_\ell(\theta_\ell) h_{\ell-1} + b_\ell$, bounded $\ell_2$ layer energy forces large pre-activation coordinates to remain sparse by Markov's inequality. Most units therefore remain inside the active transition window, while two-sided finite-difference wavelet localization (formalized in Section~\ref{sec:intro-relativity-to-ratchet}) silences sparse pre-activation outliers beyond a finite cutoff automatically. On saturating profiles such as $\tanh$, finite-width secant slopes decay directly in both tails; on piecewise-linear $\JMk{3}$ ramps, third-order finite differences vanish away from the kink while the constant positive-ray slope is absorbed into lower-stage affine fibers by Borel--Schur orthogonality (Figure~\ref{fig:ceiling-floor-sandwich}(b), Chapters~\ref{sec:antilazy-ratchet-metric} and~\ref{sec:necessity-sufficiency}).

\paragraph{Lower ratchet floor and margin self-quenching.}
From below, Ratchet Flow elevates coherent valley alignment while cross-entropy margin residuals decay exponentially as $(C - 1)e^{-\gamma}$ once clean valleys separate. Clean-data gradients therefore shut off ahead of the crossover margin $M_{\mathrm{cross}}$ before private noise accumulates enough movement to memorize outliers (Figure~\ref{fig:ceiling-floor-sandwich}(a), Chapters~\ref{sec:ratchet-flow-semigroup}--\ref{sec:bilateral-bregman-chapter} and~\ref{sec:antilazy-ratchet-metric}).

Tracking this single realized space--time trajectory from $t = 0$ avoids worst-case suprema over parameter space $\Theta$. The theory thus leaves classical uniform-convergence bounds behind and certifies unseen accuracy directly through non-asymptotic \emph{Ratchet Enclosure} (Chapter~\ref{sec:ratchet-enclosure-chapter}).

%% file: figures/fig14_mv_ratchet.tex
\begingroup
\linespread{1.0}\selectfont\normalfont\normalsize
\setlength{\unitlength}{1pt}%
\setlength{\parindent}{0pt}%
\definecolor{ink}{rgb}{0.04,0.04,0.05}%
\definecolor{slate}{rgb}{0.18,0.19,0.22}%
\definecolor{muted}{rgb}{0.24,0.25,0.28}%
\providecommand{\partsc}[1]{}\renewcommand{\partsc}[1]{{\small\color{slate}P{\scriptsize\kern0.05em A\kern0.05em R\kern0.05em T}~#1}}%
\providecommand{\partch}[1]{}\renewcommand{\partch}[1]{{\scalebox{0.90}{\small\itshape\color{slate} #1}}}%
\providecommand{\partnm}[1]{}\renewcommand{\partnm}[1]{{\small\bfseries\color{ink} #1}}%
\providecommand{\ptitle}[2]{}\renewcommand{\ptitle}[2]{{\small\textbf{(#1)}\ \textit{#2}}}%
\providecommand{\flbl}[1]{}\renewcommand{\flbl}[1]{{\small #1}}%
\providecommand{\fbf}[1]{}\renewcommand{\fbf}[1]{{\small\bfseries #1}}%
\providecommand{\fit}[1]{}\renewcommand{\fit}[1]{{\scalebox{0.90}{\small\itshape\color{slate} #1}}}%
\providecommand{\axlbl}[1]{}\renewcommand{\axlbl}[1]{{\footnotesize\color{slate} #1}}%
\providecommand{\fsm}[1]{}\renewcommand{\fsm}[1]{{\footnotesize #1}}%
\providecommand{\fsmbf}[1]{}\renewcommand{\fsmbf}[1]{{\footnotesize\bfseries #1}}%
\vbox to 206.00bp{\hbox to 456.00bp{\color{ink}%
  \begin{picture}(456.00,206.00)(0,0)%
    \put(0,0){\includegraphics[width=456.00bp,height=206.00bp]{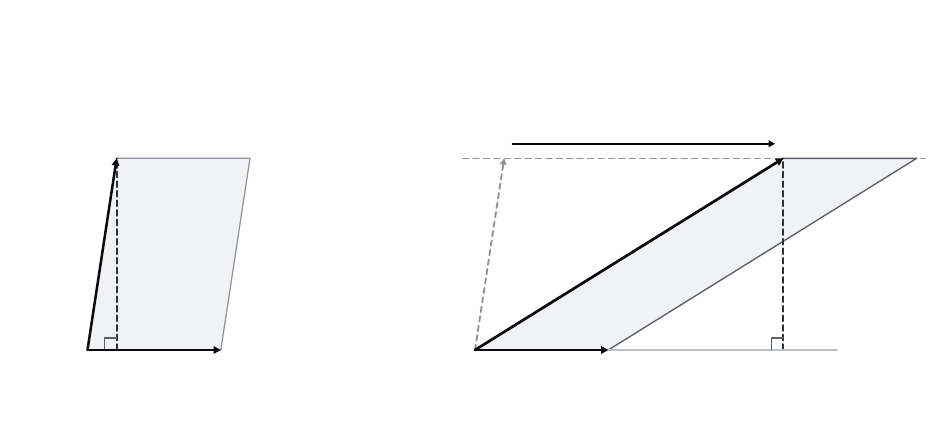}}%
    \put(3.00,182.00){\parbox{210.00bp}{\centering \ptitle{a}{Dispersion-dominated init ($t = 0$)}}}
    \put(24.00,126.00){\parbox{28.00bp}{\raggedleft \fsmbf{$p_0$}}}
    \put(61.00,82.00){\parbox{52.00bp}{\raggedright \fsm{$\sqrt{D_V}$}}}
    \put(35.00,22.00){\parbox{82.00bp}{\centering \fsm{$h$ ($F_0 \approx 0$)}}}
    \put(60.00,50.00){\parbox{54.00bp}{\raggedright \fsm{$\theta_0 \approx \tfrac{\pi}{2}$}}}
    \put(227.00,182.00){\parbox{222.00bp}{\centering \ptitle{b}{Mean elevation \& shear dilution}}}
    \put(235.00,143.00){\parbox{148.00bp}{\centering \fsm{$+g h$ ($D_V^+ = D_V$,\ area const)}}}
    \put(382.00,118.00){\parbox{36.00bp}{\raggedright \fsmbf{$p_t$}}}
    \put(381.00,80.00){\parbox{52.00bp}{\raggedright \fsm{$\sqrt{D_V}$}}}
    \put(325.00,57.50){\parbox{42.00bp}{\raggedleft \fsmbf{$\theta_t \downarrow$}}}
    \put(297.00,45.50){\parbox{70.00bp}{\raggedleft \fsmbf{$(\cos^2\theta_t \to 1)$}}}
    \put(242.00,22.00){\parbox{120.00bp}{\centering \fsm{coherent mean $F_t/\|h\|$}}}%
  \end{picture}\hss}\vss}%
\endgroup

%% file: figures/fig20_ceiling_floor_sandwich.tex
\begingroup
\linespread{1.0}\selectfont\normalfont\normalsize
\setlength{\unitlength}{1pt}%
\setlength{\parindent}{0pt}%
\definecolor{ink}{rgb}{0.04,0.04,0.05}%
\definecolor{slate}{rgb}{0.18,0.19,0.22}%
\definecolor{muted}{rgb}{0.24,0.25,0.28}%
\providecommand{\partsc}[1]{}\renewcommand{\partsc}[1]{{\small\color{slate}P{\scriptsize\kern0.05em A\kern0.05em R\kern0.05em T}~#1}}%
\providecommand{\partch}[1]{}\renewcommand{\partch}[1]{{\scalebox{0.90}{\small\itshape\color{slate} #1}}}%
\providecommand{\partnm}[1]{}\renewcommand{\partnm}[1]{{\small\bfseries\color{ink} #1}}%
\providecommand{\ptitle}[2]{}\renewcommand{\ptitle}[2]{{\small\textbf{(#1)}\ \textit{#2}}}%
\providecommand{\flbl}[1]{}\renewcommand{\flbl}[1]{{\small #1}}%
\providecommand{\fbf}[1]{}\renewcommand{\fbf}[1]{{\small\bfseries #1}}%
\providecommand{\fit}[1]{}\renewcommand{\fit}[1]{{\scalebox{0.90}{\small\itshape\color{slate} #1}}}%
\providecommand{\axlbl}[1]{}\renewcommand{\axlbl}[1]{{\footnotesize\color{slate} #1}}%
\providecommand{\fsm}[1]{}\renewcommand{\fsm}[1]{{\footnotesize #1}}%
\providecommand{\fsmbf}[1]{}\renewcommand{\fsmbf}[1]{{\footnotesize\bfseries #1}}%
\vbox to 232.00bp{\hbox to 456.00bp{\color{ink}%
  \begin{picture}(456.00,232.00)(0,0)%
    \put(0,0){\includegraphics[width=456.00bp,height=232.00bp]{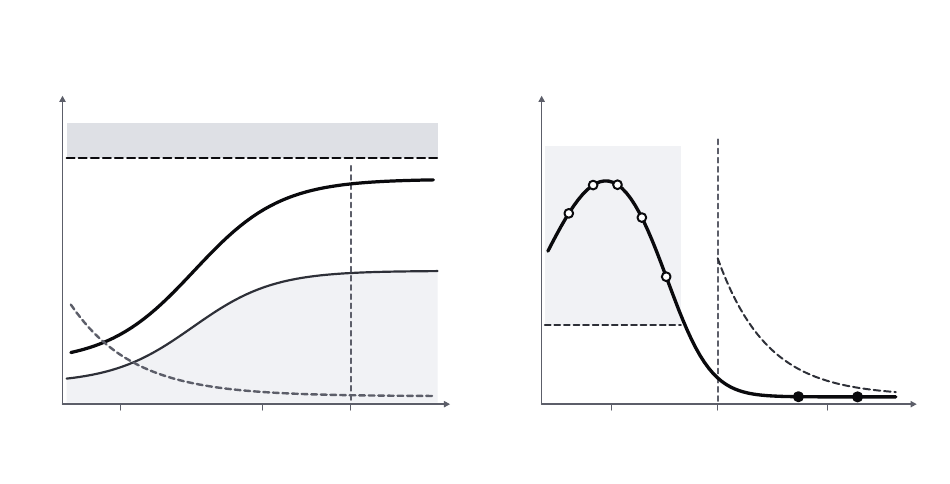}}%
    \put(16.00,206.00){\parbox{210.00bp}{\centering \ptitle{a}{Ceiling--floor generalization sandwich}}}
    \put(12.00,50.00){\rotatebox{90}{\parbox{120.00bp}{\centering \axlbl{normalized scale}}}}
    \put(35.00,160.50){\parbox{174.00bp}{\raggedright \fsmbf{Ceiling $2/\eta$}\ \ \fsm{($\Delta\tau_k$ damped)}}}
    \put(68.00,134.00){\parbox{88.00bp}{\raggedright \fsmbf{Mean $F_t$}}}
    \put(92.32,78.00){\parbox{70.00bp}{\raggedleft \fsm{Ratchet floor}}}
    \put(84.00,54.00){\parbox{96.00bp}{\raggedright \fsm{CE residual $e^{-\gamma}\!\downarrow$}}}
    \put(36.00,23.00){\parbox{44.00bp}{\centering \fsm{Peeling}}}
    \put(95.00,23.00){\parbox{62.00bp}{\centering \fsm{Elevation}}}
    \put(148.32,23.00){\parbox{40.00bp}{\centering \fsm{$t_{\mathrm{cross}}$}}}
    \put(171.32,118.00){\parbox{44.00bp}{\raggedright \fsm{Quenched}}}
    \put(32.00,6.00){\parbox{178.00bp}{\centering \axlbl{Finite-step training horizon $t$}}}
    \put(242.00,206.00){\parbox{212.00bp}{\centering \ptitle{b}{Bare-network outlier self-silencing}}}
    \put(238.00,55.00){\rotatebox{90}{\parbox{110.00bp}{\centering \axlbl{$|\Delta_h^{(k)}\sigma(z)|$}}}}
    \put(256.44,150.00){\parbox{74.00bp}{\centering \fsmbf{Active bulk}}}
    \put(264.00,64.00){\parbox{74.00bp}{\raggedright \fsm{Floor $\kappa_k > 0$}}}
    \put(349.48,134.00){\parbox{96.00bp}{\raggedright \fsm{$\ell_2$-Markov sparse}}}
    \put(349.48,119.00){\parbox{96.00bp}{\raggedright \fsm{$|S| \le \|z\|_2^2 / Z_0^2$}}}
    \put(364.48,84.00){\parbox{82.00bp}{\raggedright \fsm{$\varphi_{\mathrm{tail}}(|z|) \le c\kappa_k$}}}
    \put(265.44,23.00){\parbox{56.00bp}{\centering \fsm{$S_{\mathrm{active}}$}}}
    \put(316.48,23.00){\parbox{56.00bp}{\centering \fsm{$Z_0 \ge Z_{\mathrm{tail}}$}}}
    \put(364.28,23.00){\parbox{66.00bp}{\centering \fsm{Outliers}}}
    \put(256.00,6.00){\parbox{184.00bp}{\centering \axlbl{Bare pre-activation $|z_{\ell,j}|$ (no norm)}}}%
  \end{picture}\hss}\vss}%
\endgroup

%% file: chapters/ch01_introduction/s04_model_training_premises.tex
\subsection{Model and Training Premises}
\label{sec:intro-relativity-to-ratchet}

What minimal properties must a network, a dataset, and an optimizer possess for discrete Jet Geometry and Ratchet Flow to operate? Recall what the two-unit finite difference~\eqref{eq:intro-chain} required of the scalar activation $\sigma$. For smooth saturating profiles such as $\tanh$ or $\mathrm{arctan}$, the second difference ($k = 2$) already forms a localized wave bounded explicitly in both tails ($|\Delta_h^{(2)}\sigma(z)| \le \varphi_{\mathrm{tail}}(|z|) \le \varphi_{\mathrm{tail}}(Z_{\mathrm{cut}})$ at finite cutoffs $|z| \ge Z_{\mathrm{cut}} \ge Z_{\mathrm{tail}}$). For piecewise-linear ramps such as $\phi_+(z) := \max(z, 0)$ (standard $\mathrm{ReLU}$), the second difference is a compactly supported positive hat around the kink, and the third difference ($k = 3$) forms a compactly supported zero-mean dipole. Both families are unified through a $k$-th forward finite difference that needs no differentiability across kinks, stays strictly active on a transition band, and decays in both tails.

\begin{definition}[$k$-Jet Mother-Wavelet Class $\JMk{k}$ and Graded Family $\JM$]
\label{def:intro-jet-mother}
For any scalar map $\sigma : \mathbb{R} \to \mathbb{R}$, integer jet order $k \ge 2$, and stencil scale $h > 0$, define the \emph{$k$-th forward finite-difference jet}
\begin{equation}
  \Delta_h^{(k)}\sigma(z) \;:=\; \sum_{r=0}^{k}(-1)^{k-r}\binom{k}{r}\sigma(z + r h).
  \label{eq:canonical-jm-stencil}
\end{equation}
A map $\sigma : \mathbb{R} \to \mathbb{R}$ belongs to the \emph{$k$-Jet Mother-Wavelet Class} $\JMk{k}$ at scale $h > 0$ if:
\begin{enumerate}[label=\textup{(\arabic*)},leftmargin=2em,itemsep=2pt]
  \item \emph{Global Lipschitz regularity:} $|\sigma(z) - \sigma(z')| \le L_\sigma |z - z'|$ for all $z, z' \in \mathbb{R}$ and some $L_\sigma > 0$.
  \item \emph{Active $k$-jet core:} there exist a nonempty locus $S_{\mathrm{active}} \subseteq \mathbb{R}$ and floor $\kappa_k > 0$ such that $|\Delta_h^{(k)}\sigma(z)| \ge \kappa_k$ for all $z \in S_{\mathrm{active}}$.
  \item \emph{Finite-window tail localization:} there exist $Z_{\mathrm{tail}} \ge 0$, a monotonically non-increasing profile $\varphi_{\mathrm{tail}} : [Z_{\mathrm{tail}}, \infty) \to \mathbb{R}_{\ge 0}$, and a finite cutoff pair $(Z_{\mathrm{cut}}, \varepsilon_{\mathrm{cut}})$ with $Z_{\mathrm{cut}} \ge Z_{\mathrm{tail}}$ and $0 \le \varepsilon_{\mathrm{cut}} < \kappa_k$ satisfying $|\Delta_h^{(k)}\sigma(z)| \le \varphi_{\mathrm{tail}}(|z|)$ for all $|z| \ge Z_{\mathrm{tail}}$ and $\varphi_{\mathrm{tail}}(Z_{\mathrm{cut}}) \le \varepsilon_{\mathrm{cut}}$.
\end{enumerate}
Write $\JM := \{\JMk{k}\}_{k \ge 2}$ and $\sigma \in \JM$ (a \emph{jet-mother function}) for $\sigma \in \bigcup_{k \ge 2}\JMk{k}$. For $\varepsilon_{\mathrm{dip}} \ge 0$, the \emph{quasi-monotone subclass} $\JMk{k}^{\mathrm{qm}}(\varepsilon_{\mathrm{dip}}) \subseteq \JMk{k}$ at scale $h > 0$ adds the forward first-difference floor
\begin{equation}
  \Delta_h^{(1)}\sigma(z) \;:=\; \sigma(z + h) - \sigma(z) \;\ge\; -\varepsilon_{\mathrm{dip}}\,h \qquad \forall\, z \in \mathbb{R}.
  \label{eq:canonical-jm-qm}
\end{equation}
\end{definition}

Requiring $\varphi_{\mathrm{tail}}(Z_{\mathrm{cut}}) \le \varepsilon_{\mathrm{cut}} < \kappa_k$ at a single finite cutoff $Z_{\mathrm{cut}} \ge Z_{\mathrm{tail}}$ mirrors Definition~\ref{def:bregman-margin-loss-class}\textup{(iii)} (\emph{finite-window ratio separation}, Chapter~\ref{sec:finite-operating-windows}): it excludes non-localizing periodic waves such as $\sin(\pi z/h)$ (which would otherwise pass under the trivial Lipschitz ceiling $\varphi_{\mathrm{tail}} \equiv 2^{k-1}L_\sigma h$) while never requiring asymptotic vanishing as $R \to \infty$. Concrete witnesses in Chapter~\ref{sec:ch2} carry elementary envelopes: $\varphi_{\mathrm{tail}} \equiv 0$ on $|z| \ge 3h$ for $\phi_+ \in \JMk{3}$, and $\varphi_{\mathrm{tail}}(|z|) = 8h^2 e^{-2(|z|-2h)}$ on $|z| \ge 2h$ for $\tanh \in \JMk{2}$. Specifically, the finite-cutoff tail envelope $\varphi_{\mathrm{tail}}(Z_{\mathrm{cut}})$ of Definition~\ref{def:intro-jet-mother}\textup{(3)} enters shifted-RMSNorm $\Theta(\sqrt{m})$-spike silencing (Theorem~\ref{thm:ch10-wavelet-rms-spike-immunity}) and localized spike non-transfer (Proposition~\ref{prop:ch10-memorization-nontransfer}) in Chapter~\ref{sec:necessity-sufficiency}, whereas Chapter~\ref{sec:antilazy-ratchet-metric}'s trajectory active-bulk bound uses $\ell_2$-Markov sparsity together with global Lipschitz regularity $L_\sigma$.

Averaging~\eqref{eq:canonical-jm-qm} at $z$ and $z - h$ yields the symmetric-secant lower bound $\bar{S}_{\mathrm{sym},\sigma,h}(z) := \frac{\sigma(z + h) - \sigma(z - h)}{2h} = \frac{1}{2h}\bigl(\Delta_h^{(1)}\sigma(z) + \Delta_h^{(1)}\sigma(z - h)\bigr) \ge -\varepsilon_{\mathrm{dip}}$ identically on $\mathbb{R}$. At finite stencil scale $h > 0$, $\bar{S}_{\mathrm{sym},\sigma,h}(z)$ coincides with unit slope on active kink-free $\JMk{3}$ cones such as $[z - h, z + h] \subset (0, \infty)$ for $\phi_+$. Across dips and kinks, it averages smoothly over width $2h$ without $h \to 0$ differentiation. At fixed $h > 0$, condition~\eqref{eq:canonical-jm-qm} is strictly stronger than this symmetric bound. For instance, at $h = 1$, $\sigma_{\mathrm{spike}}(z) := \phi_+(z) + 1.5\max(0, 1 - 4|z - 0.5|) \in \JMk{3}$ obeys $\bar{S}_{\mathrm{sym},\sigma_{\mathrm{spike}},1}(z) \ge 0$ everywhere, yet fails~\eqref{eq:canonical-jm-qm} at $\varepsilon_{\mathrm{dip}} = 0$ because $\Delta_1^{(1)}\sigma_{\mathrm{spike}}(0.5) = -0.5 < 0$. When~\eqref{eq:canonical-jm-qm} holds across all $h > 0$, it is equivalent to the pointwise chord-slope floor $\sigma(v) - \sigma(u) \ge -\varepsilon_{\mathrm{dip}}(v - u)$ for all $v \ge u$. This recovers global monotonicity at $\varepsilon_{\mathrm{dip}} = 0$ and makes $\sigma_{\mathrm{mon}}(z) := \sigma(z) + \varepsilon_{\mathrm{dip}} z$ non-decreasing while preserving $\Delta_h^{(k)}\sigma_{\mathrm{mon}} \equiv \Delta_h^{(k)}\sigma$ for all $k \ge 2$.

Clearly $\varepsilon_{\mathrm{dip}} = 0$ contains all globally non-decreasing activations, including $\tanh$ and $\phi_+$. Small $\varepsilon_{\mathrm{dip}} > 0$ accommodates smooth non-monotone ramps ($\mathrm{SiLU}$, $\mathrm{GELU}$, and $\mathrm{Mish}$) across all $h > 0$, which also satisfy a bounded-excursion additive dip floor $\sigma(v) \ge \sigma(u) - \varepsilon_{\mathrm{dip}}^{\mathrm{add}}$ for all $u \le v$. At large $|\Delta| = v - u$, this yields a linear rather than quadratic negative secant defect $\Delta(\sigma(v) - \sigma(u)) \ge -\varepsilon_{\mathrm{dip}}^{\mathrm{add}}|\Delta|$ (Chapter~\ref{sec:ch2}, Table~\ref{tab:ch7-activation-witnesses}).

Definition~\ref{def:intro-jet-mother} governs discrete-jet wavelets across Parts~I--III and Book~II directly and imposes \emph{no global monotonicity} on $\mathbb{R}$. Parts~I--III and Book~II therefore cover $\tanh \in \JMk{2}$, $\mathrm{ReLU} \in \JMk{3}$, and non-monotone $\mathrm{SiLU}$, $\mathrm{GELU}$, and $\mathrm{Mish} \in \JMk{3}$ natively. The quasi-monotone subclass $\JMk{k}^{\mathrm{qm}}(\varepsilon_{\mathrm{dip}})$ enters only in Part~IV's dynamical sign and Gram closure, paired with the local active-window forward-slope floor~\eqref{eq:local-forward-slope-floor} to exclude $h$-periodic grid oscillations and route bounded negative-dip defects ($\varepsilon_{\mathrm{dip}} > 0$) into Part~III's symmetric defect $E$.

Under affine neuron coordinates $z_j = \langle w_j, x\rangle + b_j$, the discrete jet $\psi = \Delta_h^{(k)}\sigma$ acts as a generating mother wavelet. Its active core $S_{\mathrm{active}} \neq \emptyset$ excludes all affine maps ($\Delta_h^{(k)}(\alpha z + \beta) \equiv 0$) and guarantees $\Delta_h^{(2)}\sigma \neq 0$. Rather than collapsing $\JMk{k}$ onto $\JMk{2}$ with degraded Landau--Kolmogorov tail exponents, $k \ge 2$ tracks each activation's native wavelet datum $(\sigma, k, h, \kappa_k, Z_{\mathrm{tail}}, \varphi_{\mathrm{tail}})$, with $Z_{\mathrm{tail}}$ absorbing the forward stencil span $[z, z + kh]$ on the negative ray. Bounded sigmoids such as $\tanh$ enter at minimal order $k_* = 2$ ($\JMk{2}$), where $\Delta_h^{(2)}\sigma$ is already a localized zero-mean wavelet and $|\bar{S}_{\mathrm{sym},\sigma,h}(z)| \le \varphi_{\mathrm{tail},1}(|z|) \le \varphi_{\mathrm{tail},1}(Z_1)$ in both tails $|z| \ge Z_1$. Unbounded ramps ($\mathrm{ReLU}$, $\mathrm{SiLU}$, $\mathrm{GELU}_{\tanh}$, $\mathrm{Mish}$) instead carry canonical signed wavelet order $k_* = 3$ ($\JMk{3}$). Their first difference approaches $h > 0$ on the positive ray, and while $\Delta_h^{(2)}\phi_+ \ge 0$ forms a compact nonnegative hat (Chapter~\ref{sec:ch2}), order $k_* = 3$ is the minimal stencil annihilating affine growth on both rays with signed zero-sum lattice oscillation ($\sum_{m \in \mathbb{Z}} \Delta_h^{(3)}\phi_+(z + mh) = 0$).

Mirroring the volume's three guiding questions---\emph{where neural networks live, how they act, and why they generalize}---all general theorems separate \emph{Model Axioms} (Parts~I--II, prior to any loss or optimizer) from \emph{Training Axioms} feeding Ratchet Flow (Part~III) and Coherent Fitting (Part~IV).

\paragraph{\textup{(\textbf{M1})} Redundant multistage jet-fiber capacity.}
Each of $L$ nonlinear hidden stages ($\ell = 1, \dots, L$) acts through a linear parameter-to-operator embedding $A_\ell(\theta_\ell) = \mathcal{L}_\ell(\theta_\ell) + S_\ell^{\mathrm{fix}}$ into $m_\ell$ interchangeable parallel units ($\min_\ell m_\ell \ge r_{\mathrm{task}}$), summed or contracted symmetrically with optional residual skips, before a $C$-logit readout stage. This single interface covers dense matrices, equivariant CNNs, linear residual stages, and value--output attention projections. It endows parameter space with rank-drop symmetry strata ($\ker D\Phi_\theta \neq 0$) and unit-allocation redundancy.

\paragraph{\textup{(\textbf{M2})} Jet-mother nonlinearities ($\sigma \in \JM$).}
Each nonlinear stage applies a jet-mother function $\sigma \in \JMk{k}$ at finite order $k \ge 2$ and stencil scale $h > 0$ (Definition~\ref{def:intro-jet-mother}), specializing to $\JMk{k}^{\mathrm{qm}}(\varepsilon_{\mathrm{dip}})$ in Part~IV. Monotone $\JMk{2}$/$\JMk{3}$ profiles ($\tanh, \phi_+$) clear the active-shell margin $\varepsilon_{\mathrm{dip}} = 0 < w_{\min}(h) := \kappa_k(h)/(2^k h)$ at every $h > 0$. Smooth non-monotone ramps ($\mathrm{GELU}$, $\mathrm{SiLU}$, $\mathrm{Mish} \in \JMk{3}^{\mathrm{qm}}$) already obey $\bar{S}_{\mathrm{sym},\sigma,h}(0) \ge 0.5 > 0$ for all $h > 0$, yet fail $\varepsilon_{\mathrm{dip}}(h) < w_{\min}(h) = \kappa_3(h)/(8h)$ at $h = 1$ and require macroscopic stencil widths $h \ge 2\text{--}3$ above the crossovers $h \approx 1.56\text{--}2.37$ (Chapters~\ref{sec:ch2} and~\ref{sec:antilazy-ratchet-metric}).

\paragraph{\textup{(\textbf{T1})} Intrinsic data Laplacian.}
Inputs $\{(x_s, y_s)\}_{s=1}^N$ ($N \ge C \ge 2$) carry an observer-side positive-semidefinite Laplacian $L_U$ on a data graph, sampled manifold, or hierarchical DAG, never passed directly to SGD. It operates under arbitrary Borel probability measures $\pi$ on $\mathbb{R}^d$, encompassing finite datasets and non-atomic continuous laws alike (Definitions~\ref{def:ch14-valley-test-dirichlet}--\ref{def:ch16-macro-valley-partition}). Coherent task valleys separate from within-valley scatter purely via $L^2$ moments, spectral gaps, and valley contrast. Multi-epoch trajectory closure (Chapter~\ref{sec:antilazy-ratchet-metric}) enters either directly from nonzero input centroid contrast $\sigma_{\min}(X_{\mathrm{val}}) > 0$, or on zero-centroid tasks ($X_{\mathrm{val}} = 0$, $\Delta\Sigma_{\mathrm{val}} \neq 0$) from Layer-$1$ feature contrast birthed and folded across $2^P$ multimodal pockets by second-jet wavelets (Proposition~\ref{prop:ch15-phase-zero-birth}; Main Theorem~II, Theorem~\ref{thm:ch15-multimodal-power-folding}).

\paragraph{\textup{(\textbf{T2})} Finite-step Bregman--margin descent.}
Parameters evolve without regularization or projection at finite step size $\eta > 0$ along deterministic without-replacement epoch partitions $[N] = \bigsqcup_{j=1}^K \mathcal{B}_{e,j}$ ($K \ge 2$, $1 \le B_{e,j} = |\mathcal{B}_{e,j}| < N$) under a self-quenching Bregman--margin loss, such as $C$-logit cross-entropy or logistic loss. While actual forward increments across $\theta_t \to \theta_{t+1}$ evolve along dynamic ex-post step chords $S_\sigma(z_t, z_{t+1})$ of width $|\Delta z_t| = O(\eta)$, backward transport $J_{\mathrm{back}}(\theta_t)$ pairs pre-activations natively with the $1$-cochain interval secant $\bar{S}_{\mathrm{sym},\sigma,h_{\mathrm{back}}}(z) = (\sigma(z + h_{\mathrm{back}}) - \sigma(z - h_{\mathrm{back}}))/(2h_{\mathrm{back}})$ over $[z - h_{\mathrm{back}}, z + h_{\mathrm{back}}]$ rather than $h_{\mathrm{back}} \to 0$ infinitesimal derivatives, tracking any forward--backward discrepancy explicitly as Carry $r_t$ ($\varepsilon_{\mathrm{ally}}$). Across the monograph this single transport law unifies three regimes: \textup{(i)}~on kink-free linear $\JMk{3}$ chambers ($|z| > h_{\mathrm{back}}$ on $\phi_+$), $\bar{S}_{\mathrm{sym},\phi_+,h_{\mathrm{back}}}$ is independent of $h_{\mathrm{back}}$, coincides identically with the exact binary gate $\mathbf{1}_{z > 0} \in \{0, 1\}$ used directly on bias-free active cones in Main Theorem~I\textup{(1)}, and gives $\varepsilon_{\mathrm{ally}} = 0$; \textup{(ii)}~across kink-straddling or active-curvature windows ($h_{\mathrm{back}} > 0$ in Main Theorem~II and Theorem~\ref{thm:init-necessity-sufficiency}), interval pairing extracts positive second-jet curvature $c_2 > 0$ where $h_{\mathrm{back}} \to 0$ kink conventions collapse; and \textup{(iii)}~on non-monotone smooth $\JMk{3}^{\mathrm{qm}}$ ramps (certified at $h_{\mathrm{back}} \ge 2\text{--}3$ for $\mathrm{GELU}$, $\mathrm{SiLU}$, and $\mathrm{Mish}$ in Proposition~\ref{rem:ch7-forward-diff-witnesses} for Theorem~\ref{thm:ch10-autonomous-m2-cesgd}), macro-interval averaging dilutes negative micro-dips below $w_{\min}(h_{\mathrm{back}})$ while absorbing chord--secant Carry into the Bregman descent budget. The resulting non-commuting epoch geometry, finite-step stability ceiling, and kink-crossing Carry mechanics are developed in Chapters~\ref{sec:hyperbolic-coupled-chapter}, \ref{sec:antilazy-ratchet-metric}, and~\ref{sec:contagion-infinity}--\ref{sec:finite-operating-windows}.

Dropping any one of these four premises destroys stage-wise generalization for an explicit structural reason. Violating~\textup{(\textbf{M1})} removes symmetry fibers and shear dilution, while replacing~\textup{(\textbf{M2})} by linear activations ($\Delta_h^{(2)}\sigma \equiv 0$) kills Part~B identically and collapses depth to one operator. Violating~\textup{(\textbf{T1})} with uniform random labels pours almost all initial residual energy into high frequencies, forcing memorization. Violating~\textup{(\textbf{T2})} via squared loss or $\eta \to 0$ gradient flow removes exponential margin self-quenching and the $2/\eta$ tension ceiling. Replacing proper mini-batches ($1 \le B < N$) with full-batch updates forfeits sub-EoS ($\lambda_{\max} < 2/\eta$) two-batch holonomy escape $[T_{\mathcal{B}_1}, T_{\mathcal{B}_2}]$ from symmetric rank-deficient and parity saddles (Theorem~\ref{thm:ch12-holonomy-saddle-escape} and Theorem~\ref{thm:init-necessity-sufficiency}). Fixing the substrate~\textup{(\textbf{M1})} and~\textup{(\textbf{T2})} (whose Bregman--margin converse is isolated in Proposition~\ref{prop:ch13-exponential-vs-quadratic}), Chapter~\ref{sec:necessity-sufficiency} pairs sufficiency for Data Laplacians~\textup{(\textbf{T1})}, Jet Mother Wavelets~\textup{(\textbf{M2})}, and realistic non-degenerate initialization with concrete failure witnesses.

%% file: chapters/ch01_introduction/s05_chapter_by_chapter_roadmap_monograph.tex
\subsection{Roadmap of the Monograph}
\label{sec:intro-roadmap}

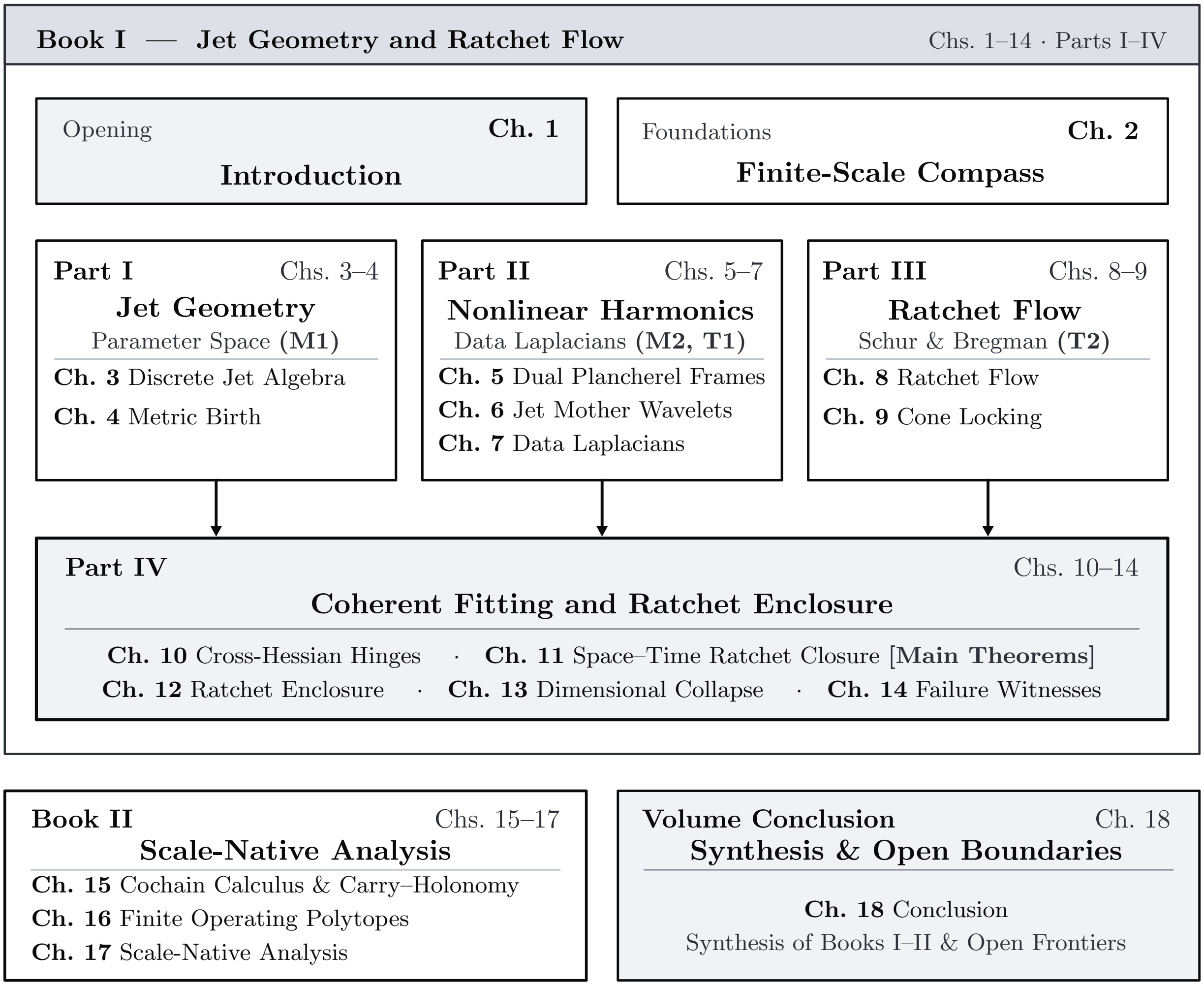
\begin{figure}[!ht]
\centering
\resizebox{\textwidth}{!}{\input{figures/fig00_monograph_architecture.tex}}
\caption{Foundational map (\emph{Leitfaden}) of the monograph: \textbf{Book~I} (\emph{Jet Geometry and Ratchet Flow}, Chapters~\ref{sec:intro}--\ref{sec:necessity-sufficiency}) opens with Chapters~\ref{sec:intro}--\ref{sec:scale-native-analysis} and establishes \emph{where neural networks live} (Parts~I--II), \emph{how they act} (Part~III), and \emph{why they generalize} up through \emph{Ratchet Enclosure} (Part~IV); \textbf{Book~II} (\emph{Scale-Native Analysis}, Chapters~\ref{sec:contagion-infinity}--\ref{sec:part5-scale-native-positioning}) extracts the standalone algebra over rings, polytopes, and ordered fields; and Chapter~\ref{sec:conclusion} synthesizes both books as the Volume Conclusion.}
\label{fig:monograph-architecture}
\end{figure}

With the four premises~\textup{(\textbf{M1})}--\textup{(\textbf{M2})} and~\textup{(\textbf{T1})}--\textup{(\textbf{T2})} in place, Figure~\ref{fig:monograph-architecture} maps the two-book foundations of the monograph. \textbf{Book~I} (\emph{Jet Geometry and Ratchet Flow: Finite-Scale Theory of Neural Generalization}, Chapters~\ref{sec:intro}--\ref{sec:necessity-sufficiency}) opens with this Introduction (Chapter~\ref{sec:intro}) and the foundational compass Chapter~\ref{sec:scale-native-analysis} (\emph{Finite-Scale Compass}), and then unites Jet Geometry under~\textup{(\textbf{M1})} (Part~I, Chapters~\ref{sec:jet-algebra}--\ref{sec:singular-filtration}), Data Laplacians and Nonlinear Harmonic Analysis coupling~\textup{(\textbf{M2})} with~\textup{(\textbf{T1})} (Part~II, Chapters~\ref{sec:ch1}--\ref{sec:data-scaling}), and Ratchet Flow under~\textup{(\textbf{T2})} (Part~III, Chapters~\ref{sec:ratchet-flow-semigroup}--\ref{sec:hyperbolic-coupled-chapter}) across depth ($\ell \mapsto \ell + 1$) and training time ($t \mapsto t + 1$) in Coherent Fitting and Ratchet Enclosure (Part~IV, Chapters~\ref{sec:hinge-optimize}--\ref{sec:necessity-sufficiency}). \textbf{Book~II} (\emph{Scale-Native Analysis: Cochain Carry, Borel Cones, and Operating Polytopes}, Chapters~\ref{sec:contagion-infinity}--\ref{sec:part5-scale-native-positioning}) then extracts the finite-scale laws uncovered in Book~I directly into three standalone chapters over abstract commutative rings, log-tropical polytopes, and arbitrary linear ordered fields, before the Volume Conclusion (Chapter~\ref{sec:conclusion}) synthesizes both books.

Two complementary reading layers run through Figure~\ref{fig:monograph-architecture}. Readers seeking the \emph{direct deductive spine to Part~IV and Main Theorems~I--II} can follow Chapters~\ref{sec:jet-algebra}, \ref{sec:ch2} (Proposition~\ref{rem:ch7-forward-diff-witnesses}), \ref{sec:data-scaling}, and~\ref{sec:ratchet-flow-semigroup}--\ref{sec:hyperbolic-coupled-chapter} straight into Chapters~\ref{sec:hinge-optimize}--\ref{sec:necessity-sufficiency}. Along that spine, Chapter~\ref{sec:hyperbolic-coupled-chapter}'s $(1 - s^2)$ hyperbolic coupled contraction and two-batch holonomy directly power Main Theorem~I's unfrozen Ratchet closure ($1 : 1$ equal-rate positively homogeneous $\JMk{3}$ and bilateral-cone depth-$L$ multiclass co-evolution) and parity-saddle breakout, while Chapter~\ref{sec:jet-algebra}'s discrete second-jet algebra $\Delta_h^{(2)}\sigma$ and Chapter~\ref{sec:data-scaling}'s Data-DAG shell exposure directly power Main Theorem~II's zero-centroid $2^P \to C$ multimodal pocket folding and Chapter~\ref{sec:dimensional-collapse}'s staircase learnability boundary. Alongside the direct spine, Chapter~\ref{sec:singular-filtration}, Chapter~\ref{sec:ch1}, and Section~\ref{sec:ch3} (Proposition~\ref{prop:ch8-tension-split-uncertainty} and Theorem~\ref{thm:3-5-redundant}) develop standalone geometric and harmonic foundations---singularity filtrations, Metric Birth, Dual Plancherel frames, and redundancy-tension dilution---which reunite with the algebraic trunk in Book~II.

\paragraph{Chapter~\ref{sec:scale-native-analysis}: Finite-Scale Compass --- Foundations and Preview of Book~II.}
Chapter~\ref{sec:scale-native-analysis} defines Scale-Native Analysis positively as Carry-preserving finite-scale algebra inside bounded interior Operating Windows, establishing the three-way limit fence and two finite-scale principles. It contrasts finite-difference laws with continuum physics, distills the five irreducible primitives, and presents the four-tier foundation pyramid (Figure~\ref{fig:layered-modular-architecture}) as an upfront chapter-by-chapter compass.

\paragraph{Part~I: Jet Geometry --- Where Neural Networks Live: Parameter Space (Chapters~\ref{sec:jet-algebra}--\ref{sec:singular-filtration}).}
Finite-width networks with redundant parallel units~\textup{(\textbf{M1})} and nonsmooth activation kinks do not live on a constant-rank smooth manifold. Chapter~\ref{sec:jet-algebra} (\emph{Discrete Jet Algebra}) builds smoothness-free discrete second-order composition ($\Delta_h^{(2)}\sigma$), the step-$2$ Carry cochain group $T^{(2)}(V)$, and the kernel-fiber second-order escape tensor (Stage Ratchet), directly feeding zero-centroid contrast birth and Part~III's second-jet commutators. Chapter~\ref{sec:singular-filtration} (\emph{Metric Birth}) then classifies local singularity filtrations separating active splits from inert gauge orbits, and establishes $2/\eta$ curvature drift and finite-stencil quadratic $t^2$ multidimensional Schur rank birth (Section~\ref{sec:coupling}).

\paragraph{Part~II: Data Laplacians and Nonlinear Harmonic Analysis --- Where Neural Networks Live: Signal and Data Space (Chapters~\ref{sec:ch1}--\ref{sec:data-scaling}).}
Parameter geometry alone cannot distinguish generalizable structure from sample noise. Chapter~\ref{sec:ch1} (\emph{Dual Plancherel Frames}) pairs localized activation wavelets~\textup{(\textbf{M2})} with intrinsic data Laplacians~\textup{(\textbf{T1})} across a two-axis spectrogram. Chapter~\ref{sec:ch2} (\emph{Jet Mother Wavelets}) constructs localized $\JMk{q}$ and quasi-monotone $\JMk{q}^{\mathrm{qm}}(\varepsilon_{\mathrm{dip}})$ mother-wavelet witnesses across $\tanh$, $\mathrm{ReLU}$, $\mathrm{SiLU}$, $\mathrm{GELU}$, and $\mathrm{Mish}$ alongside fiber mean--variance shear dilution and tension--split uncertainty (Section~\ref{sec:ch3}). Chapter~\ref{sec:data-scaling} (\emph{Data Laplacians}) characterizes data-DAG spectral gaps and label-quotient Dirichlet energy separating coherent semantic valleys from shuffled noise.

\paragraph{Part~III: Ratchet Flow --- How They Act (Chapters~\ref{sec:ratchet-flow-semigroup}--\ref{sec:hyperbolic-coupled-chapter}).}
Before returning to multilayer backpropagation, Part~III isolates Ratchet Flow as pure finite-dimensional linear and convex algebra. Chapter~\ref{sec:ratchet-flow-semigroup} (\emph{Ratchet Flow}) introduces the primal--dual Ratchet algebra $(H_{\mathrm{coh}} + H_\perp, V)$, whose linear adjoint annihilation defeats correlation interference without independence assumptions or Leave-One-Out shadow networks, and lifts sequential Schur heights to rank-$r$ Grassmannian bundles and shear-free Matrix AM--GM floors (Sections~\ref{sec:rays-to-subspaces-intuition}--\ref{sec:matrix-amgm-cones}). Chapter~\ref{sec:hyperbolic-coupled-chapter} (\emph{Cone Locking}) couples simultaneous primal and dual updates at finite step $\eta > 0$, proving irreversible $(1 - s^2)$ hyperbolic teeth, two-batch holonomy escape, bilateral Loewner cone retention, and exponential Bregman--margin self-quenching past $M_{\mathrm{cross}}$ (Sections~\ref{sec:why-unchecked-elevation-fails}--\ref{sec:ratchet-foliations}).

\paragraph{Part~IV: Coherent Fitting and Ratchet Enclosure --- Why They Generalize (Chapters~\ref{sec:hinge-optimize}--\ref{sec:necessity-sufficiency}).}
Part~IV unites Parts~I--III across space ($\ell \mapsto \ell + 1$) and time ($t \mapsto t + 1$). Chapter~\ref{sec:hinge-optimize} couples data and parameters through the Cross-Hessian Hinge, shows why spatial gating requires at least three weight layers, and derives the bare usable depth ceiling $L_{\max}$. Chapter~\ref{sec:antilazy-ratchet-metric} composes directed spatial and temporal Ratchet updates on bare~\textup{(\textbf{M1})+(\textbf{M2})} stacks ($2 \le L \le L_{\max}$) along deterministic without-replacement epoch partitions, using zero martingales or batch randomness. Section~\ref{sec:ch15-unfrozen-ratchet} establishes three pillar theorems uniting Parts~I--III alongside Phase-$0$ contrast birth (Proposition~\ref{prop:ch15-phase-zero-birth}). \textbf{Main Theorem~I} (Theorem~\ref{thm:ch15-unfrozen-euler-ratchet}) delivers unfrozen Ratchet closure without hidden-layer freeze balls: phase-free $1 : 1$ equal-rate arrival from $t = 0$ on $2$-layer positively homogeneous $\JMk{3}$ cones, conditional $(h_{\mathrm{jet}}, h_{\mathrm{back}})$-decoupled bilateral-cone closure across depth-$L$ multiclass stacks, and the sharp bounded-activation quadratic-model step ceiling. \textbf{Main Theorem~II} (Theorem~\ref{thm:ch15-multimodal-power-folding}) proves that data-blind Rademacher $2$-jet power amplification folds $2^P$ noisy zero-centroid multimodal pockets across curved $\JMk{k}$ activations and rotated signal subspaces onto $C$ class fibers---achieving $(d, 2^P)$-free step-$0$ SNR dominance and $O(\log(d/P) + 1)$ amplification steps---and drives an Era-$1 \to$ Era-$2$ coarse-to-fine Bregman self-quenching cascade. Complementing both, Theorem~\ref{thm:ch10-autonomous-m2-cesgd} proves deterministic $t = 0$ epoch-partition closure across bare biased depth-$L$ stacks, general $(N, C)$ valleys, and monotone or non-monotone $\JMk{k}^{\mathrm{qm}}$ activations ($\tanh$, $\mathrm{ReLU}$, $\mathrm{SiLU}$, $\mathrm{GELU}$, and $\mathrm{Mish}$).

Chapter~\ref{sec:ratchet-enclosure-chapter} replaces hypothesis-space uniform convergence with pathwise \emph{Ratchet Enclosure} over arbitrary size-independent finite populations and continuous Borel probability laws $\pi$ on $\mathbb{R}^d$ (Definition~\ref{def:ch16-macro-valley-partition}, Propositions~\ref{prop:ch16-effective-lipschitz-borel} and~\ref{prop:ch16-wall2-eintra}). Using $(N, m)$-free Bregman Lipschitzness and the $2 \times 2$ anisotropic spatial filter without fine cell meshes, it encloses unseen Borel test risk across general $(N, C)$ depth-$L$ stacks, covering canonical class-fiber ($M_{\mathrm{val}} = C$), general sub-class macro-valley ($M_{\mathrm{val}} > C$), wavelet-folded multimodal ($M_{\mathrm{val}} = 2^P + 1 \to C$), and phase-free $1 : 1$ equal-rate macroscopic-ball ($\Theta(\|\mu\|_2)$) domains (Theorem~\ref{thm:ch10-unseen-test-generalization}, Corollaries~\ref{cor:ch16-end-to-end-ratchet}--\ref{cor:ch16-equal-rate-macroscopic-enclosure}). On zero-parallel-variance valleys and discrete quotient DAGs, a sample budget of $O(C\log(C/\delta_{\mathrm{data}}))$ suffices, plus an explicit contrast-SNR term~\eqref{eq:ch16-nmin-macro} when $\sigma_{\parallel,\pi}^2 > 0$.

Chapter~\ref{sec:dimensional-collapse} establishes three-stage dimensional collapse mediated by the Data Laplacian. First, anisotropic contraction collapses ambient dimension $d \to r_{\mathrm{low}}$ onto macro-valleys (Theorem~\ref{thm:ch17-cylindrical-collapse}). Second, hierarchical Data-DAG quotients reduce exponential product tables $\prod_\ell M_\ell$ to additive stage counts (Theorems~\ref{thm:ch17-hierarchical-quotient-collapse} and~\ref{thm:ch17-terminal-macro-valley-enclosure}). Third, coarse-to-fine spectral ordering replaces $\binom{d}{r_{\mathrm{out}}}$ subset search alongside its flat-spectrum converse (Propositions~\ref{prop:ch17-spectral-search-collapse} and~\ref{prop:ch17-curse-return-converse}). Within Stage~$2$, Theorem~\ref{thm:ch17-xor-tree-staircase-boundary} isolates a sharp autonomous-discovery dichotomy: $O(d)$-table binary XOR trees compose into global $d$-bit parity ($D_{\mathrm{Lap}} = 1$), which is exponentially hard for adaptive correlation/oracle learners, whereas staircase Data-DAGs with stagewise low-order exposure (Theorem~\ref{thm:10-4-dag}\textup{(2)}) fold autonomously in polynomial samples and steps. Chapter~\ref{sec:necessity-sufficiency} completes Part~IV by pairing sufficiency with concrete failure witnesses for Data Laplacians ($D_{\mathrm{Lap}}(y) \in [0, 1]$), Jet Mother Wavelets, and active-window initialization.

\paragraph{Book~II: Scale-Native Analysis --- Cochain Carry, Borel Cones, and Operating Polytopes (Chapters~\ref{sec:contagion-infinity}--\ref{sec:part5-scale-native-positioning}).}
Where Book~I (Chapters~\ref{sec:intro}--\ref{sec:necessity-sufficiency}) completes the finite-scale theory of neural generalization up through Ratchet Enclosure, Book~II extracts the underlying discrete structures directly into three self-contained chapters independent of deep learning. Chapter~\ref{sec:contagion-infinity} (\emph{Cochain Calculus and Carry--Holonomy Duality}) develops the shifted discrete Leibniz rule, the step-$2$ Carry cochain group $T^{(2)}(M)$ with its Alexander--Whitney cup product and $\Sym \oplus \Skew$ split, $1$-cochain interval secants, the abelianization kernel $\ker\pi_{\mathrm{ab}}$, Discrete Chen--Holonomy Duality, and kink-crossing Carry. Chapter~\ref{sec:finite-operating-windows} (\emph{Finite Operating Polytopes}) develops log-tropical operating polytopes, Farkas recession cones $\mathrm{rec}(P) = \ker A \cap \{C v \le 0\}$ classifying classical limits as wall-deleted boundary rays, the Operating Window Triangle, and single-cutoff finite-window moduli. Chapter~\ref{sec:part5-scale-native-positioning} (\emph{Scale-Native Analysis}) proves split-Borel $B(r, \mathbb{F})$ unipotent annihilation with rational $LDL^\top$ sum-of-squares certificates, separates the reversible rational Cayley Lorentz group $SO^+(1, 1, \mathbb{F})$ from the irreversible $(1 - s^2)$ causal cone compression semigroup over arbitrary linear ordered fields, establishes the $r = 1$ versus $r \ge 2$ non-commutative conjugation boundary, and synthesizes Book~I across the three-tier algebraic stratification.

\paragraph{Volume Conclusion (Chapter~\ref{sec:conclusion}).}
Standing at the volume top level after Books~I and~II, Chapter~\ref{sec:conclusion} synthesizes both Book~I's neural generalization trunk and Book~II's algebraic foundations, records the conceptual genesis of the coordinate system, and delineates the scope and explicit hypothesis boundaries of this volume.

%% file: figures/fig00_monograph_architecture.tex
\begingroup
\linespread{1.0}\selectfont\normalfont\normalsize
\setlength{\unitlength}{1pt}%
\setlength{\parindent}{0pt}%
\definecolor{ink}{rgb}{0.04,0.04,0.05}%
\definecolor{slate}{rgb}{0.18,0.19,0.22}%
\definecolor{muted}{rgb}{0.24,0.25,0.28}%
\providecommand{\partsc}[1]{}\renewcommand{\partsc}[1]{{\small\color{slate}P{\scriptsize\kern0.05em A\kern0.05em R\kern0.05em T}~#1}}%
\providecommand{\partch}[1]{}\renewcommand{\partch}[1]{{\scalebox{0.90}{\small\itshape\color{slate} #1}}}%
\providecommand{\partnm}[1]{}\renewcommand{\partnm}[1]{{\small\bfseries\color{ink} #1}}%
\providecommand{\ptitle}[2]{}\renewcommand{\ptitle}[2]{{\small\textbf{(#1)}\ \textit{#2}}}%
\providecommand{\flbl}[1]{}\renewcommand{\flbl}[1]{{\small #1}}%
\providecommand{\fbf}[1]{}\renewcommand{\fbf}[1]{{\small\bfseries #1}}%
\providecommand{\fit}[1]{}\renewcommand{\fit}[1]{{\scalebox{0.90}{\small\itshape\color{slate} #1}}}%
\providecommand{\axlbl}[1]{}\renewcommand{\axlbl}[1]{{\footnotesize\color{slate} #1}}%
\providecommand{\fsm}[1]{}\renewcommand{\fsm}[1]{{\footnotesize #1}}%
\providecommand{\fsmbf}[1]{}\renewcommand{\fsmbf}[1]{{\footnotesize\bfseries #1}}%
\vbox to 374.00bp{\hbox to 456.00bp{\color{ink}%
  \begin{picture}(456.00,374.00)(0,0)%
    \put(0,0){\includegraphics[width=456.00bp,height=374.00bp]{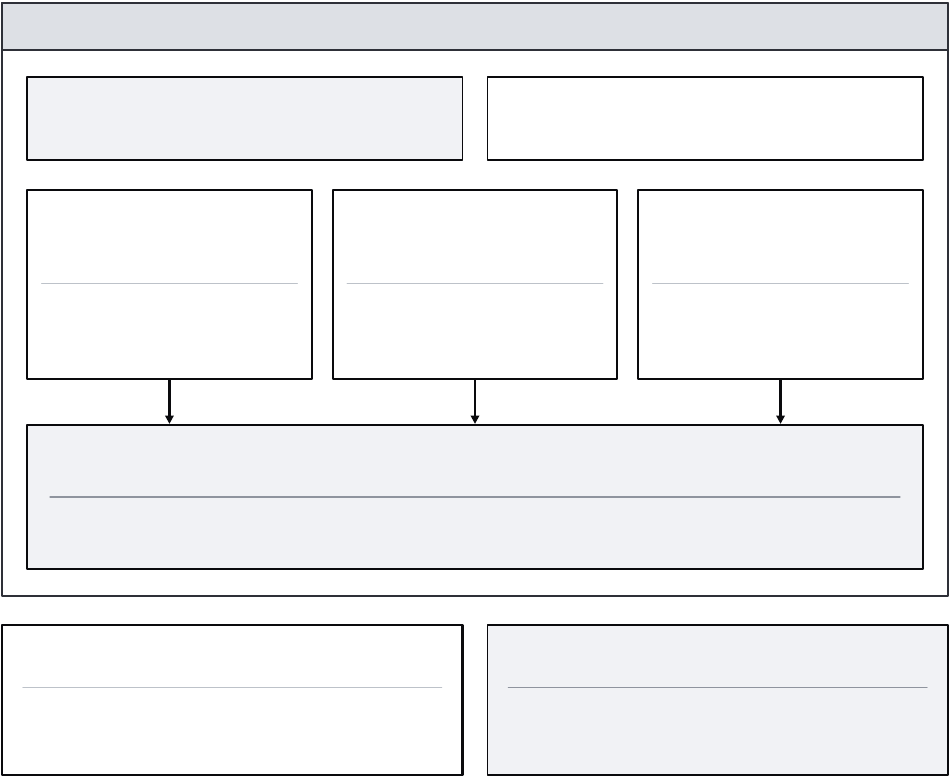}}%
    \put(13.00,357.20){\parbox{430.00bp}{\raggedright {\small\bfseries Book I\ \ ---\ \ Jet Geometry and Ratchet Flow\hfill{\footnotesize\mdseries\color{slate}Chs.\ 1--14 $\cdot$ Parts I--IV}}}}
    \put(23.00,323.50){\parbox{189.00bp}{\raggedright {\footnotesize\color{slate}Opening\hfill{\small\bfseries\color{ink}Ch.\ 1}}}}
    \put(21.00,306.50){\parbox{193.00bp}{\centering {\normalsize\bfseries Introduction}}}
    \put(244.00,323.50){\parbox{189.00bp}{\raggedright {\footnotesize\color{slate}Foundations\hfill{\small\bfseries\color{ink}Ch.\ 2}}}}
    \put(242.00,306.50){\parbox{193.00bp}{\centering {\normalsize\bfseries Finite-Scale Compass}}}
    \put(19.50,270.00){\parbox{123.67bp}{\raggedright {\small\bfseries Part I\hfill{\color{slate}\mdseries Chs.\ 3--4}}}}
    \put(17.00,255.00){\parbox{128.67bp}{\centering {\normalsize\bfseries Jet Geometry}}}
    \put(17.00,242.50){\parbox{128.67bp}{\centering {\footnotesize\color{slate}Parameter Space \textbf{(M1)}}}}
    \put(19.50,229.00){\parbox[t]{126.67bp}{\raggedright {\footnotesize\hangindent=2.55em\hangafter=1\textbf{Ch.\ 3}\ Discrete Jet Algebra\par}\vspace{4.0pt}{\footnotesize\hangindent=2.55em\hangafter=1\textbf{Ch.\ 4}\ Metric Birth\par}}}
    \put(166.17,270.00){\parbox{123.67bp}{\raggedright {\small\bfseries Part II\hfill{\color{slate}\mdseries Chs.\ 5--7}}}}
    \put(163.67,255.00){\parbox{128.67bp}{\centering {\normalsize\bfseries Nonlinear Harmonics}}}
    \put(163.67,242.50){\parbox{128.67bp}{\centering {\footnotesize\color{slate}Data Laplacians \textbf{(M2, T1)}}}}
    \put(166.17,229.50){\parbox[t]{126.67bp}{\raggedright {\footnotesize\hangindent=2.55em\hangafter=1\textbf{Ch.\ 5}\ Dual Plancherel Frames\par}\vspace{1.8pt}{\footnotesize\hangindent=2.55em\hangafter=1\textbf{Ch.\ 6}\ Jet Mother Wavelets\par}\vspace{1.8pt}{\footnotesize\hangindent=2.55em\hangafter=1\textbf{Ch.\ 7}\ Data Laplacians\par}}}
    \put(312.83,270.00){\parbox{123.67bp}{\raggedright {\small\bfseries Part III\hfill{\color{slate}\mdseries Chs.\ 8--9}}}}
    \put(310.33,255.00){\parbox{128.67bp}{\centering {\normalsize\bfseries Ratchet Flow}}}
    \put(310.33,242.50){\parbox{128.67bp}{\centering {\footnotesize\color{slate}Schur \& Bregman \textbf{(T2)}}}}
    \put(312.83,229.00){\parbox[t]{126.67bp}{\raggedright {\footnotesize\hangindent=2.55em\hangafter=1\textbf{Ch.\ 8}\ Ratchet Flow\par}\vspace{4.0pt}{\footnotesize\hangindent=2.55em\hangafter=1\textbf{Ch.\ 9}\ Cone Locking\par}}}
    \put(24.00,157.00){\parbox{408.00bp}{\raggedright {\small\bfseries Part IV\hfill{\color{slate}\mdseries Chs.\ 10--14}}}}
    \put(23.00,142.00){\parbox{410.00bp}{\centering {\normalsize\bfseries Coherent Fitting and Ratchet Enclosure}}}
    \put(21.00,122.50){\parbox{414.00bp}{\centering {\footnotesize \textbf{Ch.\ 10}\ Cross-Hessian Hinges \quad$\cdot$\quad \textbf{Ch.\ 11}\ Space--Time Ratchet Closure\ {\color{slate}\textbf{[Main Theorems]}}}}}
    \put(21.00,109.50){\parbox{414.00bp}{\centering {\footnotesize \textbf{Ch.\ 12}\ Ratchet Enclosure \quad$\cdot$\quad \textbf{Ch.\ 13}\ Dimensional Collapse \quad$\cdot$\quad \textbf{Ch.\ 14}\ Failure Witnesses}}}
    \put(11.00,61.00){\parbox{201.00bp}{\raggedright {\small\bfseries Book II\hfill{\color{slate}\mdseries Chs.\ 15--17}}}}
    \put(6.00,48.00){\parbox{211.00bp}{\centering {\normalsize\bfseries Scale-Native Analysis}}}
    \put(11.00,35.50){\parbox[t]{203.00bp}{\raggedright {\footnotesize\hangindent=2.55em\hangafter=1\textbf{Ch.\ 15}\ Cochain Calculus \& Carry--Holonomy\par}\vspace{1.8pt}{\footnotesize\hangindent=2.55em\hangafter=1\textbf{Ch.\ 16}\ Finite Operating Polytopes\par}\vspace{1.8pt}{\footnotesize\hangindent=2.55em\hangafter=1\textbf{Ch.\ 17}\ Scale-Native Analysis\par}}}
    \put(244.00,61.00){\parbox{201.00bp}{\raggedright {\small\bfseries Volume Conclusion\hfill{\color{slate}\mdseries Ch.\ 18}}}}
    \put(239.00,48.00){\parbox{211.00bp}{\centering {\normalsize\bfseries Synthesis \& Open Boundaries}}}
    \put(242.00,26.50){\parbox{205.00bp}{\centering {\footnotesize \textbf{Ch.\ 18}\ Conclusion}}}
    \put(242.00,13.00){\parbox{205.00bp}{\centering {\footnotesize\color{slate}Synthesis of Books I--II \& Open Frontiers}}}%
  \end{picture}\hss}\vss}%
\endgroup

%% file: chapters/ch01_introduction/s06_geometric_positioning_epistemic_tiers.tex
\subsection{Positioning and Epistemic Tiers}
\label{sec:intro-physics-inversion}
\label{sec:intro-glossary}

Because Parts~I--IV employ dual connections, block-Schur foliations, trace/trace-free matrix splits, and discrete compositional Ratchet updates while excluding continuum limits from core proofs, we clarify how this framework relates to differential geometry, physics, and asymptotic learning theory (Table~\ref{tab:relativity-to-jet-ratchet}). Just as Amari brought differential geometry into statistics without importing gravity \cite{amari1985differential,amari2000methods}, our subject is strictly neural networks, not physics. Continuum flows, infinite-width limits, and unsigned Gr\"onwall bounds had to be replaced by exact discrete-jet algebra because physics has no counterpart to avoiding sample-noise memorization.

Historically, none of the geometric tools in this volume began by importing physical metaphors. Analyzing why finite-step SGD fits shared coarse structure ahead of private noise \cite{hamaguchi2026coherent} showed that flat Euclidean cosines distort under feature growth, while classical Fisher inverse metrics blow up along rank-drop fibers $\ker D\Phi_\theta \neq 0$. Formulating multilayer training directly on the discrete jet bundle forced block-Schur quotients, dissipative $(1 - s^2)$ contractions, and orthogonal curvature splits in pure finite-dimensional linear algebra. On each constant-rank differentiable slice, these constructions recover the smooth instruments of Riemann, Levi-Civita, Ehresmann, Porteous, Hamilton, and Amari \cite{ehresmann1951,porteous1971,hamilton1982three,deturck1983deforming,amari1985differential}.

This places \emph{Jet Geometry and Ratchet Flow} at the exact finite-scale center of a classical positioning triangle. \emph{Amari's regular information geometry} \cite{amari1985differential,doi:10.1162/089976698300017746,amari2000methods} achieves invariance under smooth reparameterizations by inverting the global Fisher metric $G_F^{-1}$, yet stalls on rank-drop strata $\ker D\Phi_\theta \neq 0$ \cite{fukumizu-amari-2000}. \emph{Dinh's scale-gauge critique} \cite{arXiv:1703.04933} proves that Euclidean curvature measures and weight-norm proxies collapse under interlayer rescalings $(\alpha W_1, \alpha^{-1} W_2)$, without supplying a singularity-safe metric or dynamical law. \emph{Watanabe's Singular Learning Theory} \cite{watanabe2009algebraic,arXiv:1208.6338} resolves degenerate fibers $\ker D\Phi_\theta \neq 0$ through algebraic-geometric blow-ups, yet operates in the $N \to \infty$ Bayesian Laplace limit rather than finite-step optimization. At finite $(m, N, L, \eta, h)$, Schur-locked Ratchet denominators unify all three corners: they eliminate Dinh scales and Borel shears while traversing rank-drop singularities smoothly, with neither global $G_F^{-1}$ inversion nor $N \to \infty$ Laplace integration.

\begin{table}[ht]
\centering
\small
\setlength{\tabcolsep}{6pt}
\renewcommand{\arraystretch}{1.32}
\caption{Classical smooth-manifold flows versus discrete Ratchet metric flow.}
\label{tab:relativity-to-jet-ratchet}
\begin{tabular}{@{}>{\raggedright\arraybackslash}p{0.19\textwidth}>{\raggedright\arraybackslash}p{0.34\textwidth}>{\raggedright\arraybackslash}p{0.40\textwidth}@{}}
\toprule
Dimension & Classical Smooth-Manifold Flow & Discrete Ratchet Metric Flow \\
\midrule
\textbf{1.\ Signature} & Fixed positive-definite $g \succ 0$ & Rank-mutating Part~A ($+$) / Part~B ($-$) \\
\addlinespace[3.5pt]
\textbf{2.\ Coupling} & Single metric on one manifold & Primal--dual pairing across hidden and readout cuts \\
\addlinespace[3.5pt]
\textbf{3.\ Step Scale} & Continuous-time PDE ($\eta \to 0$) & Finite step $\eta > 0$ with $(1 - s^2)$ contraction and Carry \\
\addlinespace[3.5pt]
\textbf{4.\ Spatial Mixing} & Local parabolic maximum principle & Non-local stage mixing $A_\ell(0)\Delta h_{\ell-1}$ \\
\addlinespace[3.5pt]
\textbf{5.\ Action} & Smooth curvature diffusion & Symmetry breaking, Metric Birth, fiber freezing \\
\bottomrule
\end{tabular}
\end{table}

Mathematical definitions appear progressively at the point they are first needed rather than being front-loaded here. Every numbered theorem, proposition, corollary, and supporting lemma in the monograph is proved in Appendix~\ref{app:proofs} and accompanied by a machine-checked Lean~4 formalization \cite{demoura2021lean4} indexed in Appendix~\ref{app:lean-index} (\ifarxiv\else companion volumes \texttt{appendix\_proofs.pdf} and \texttt{appendix\_lean.pdf}; \fi$336$ modular files, $4{,}731$ declarations, zero \texttt{sorry}). Chapters~\ref{sec:intro}, \ref{sec:scale-native-analysis}, and~\ref{sec:conclusion} are framing synthesis chapters without standalone theorems.

\emph{Verification scope:} Lean~4 certifies deductive soundness ($H \implies C$) from foundational axioms together with non-vacuity of finite-dimensional witnesses. Whether a particular empirical dataset or training run satisfies premises~\textup{(\textbf{M1})}--\textup{(\textbf{M2})} and~\textup{(\textbf{T1})}--\textup{(\textbf{T2})} remains an empirical modeling question checked separately, for example via the Dirichlet smoothness index $D_{\mathrm{Lap}}(y)$ in Chapter~\ref{sec:necessity-sufficiency}. To keep every neural result's hypothesis footprint transparent across Book~I, each Book~I statement sits in one of four epistemic tiers (whereas Book~II consists purely of standalone algebraic and polyhedral theorems proved directly from ring, order, and linear-inequality axioms).

\paragraph{\emph{[Unconditional Identity].}}
Exact algebraic, secant, jet-group, Plancherel, or Ratchet-algebra identities holding for all finite parameters without regime restrictions.

\paragraph{\emph{[Local Normal Form].}}
Exact geometric decompositions or reduced local recursions on an explicitly specified locus. Examples include a stationary plateau $D_\theta L = 0$, a singular stratum, a dual coordinate chart, a Schur-reduced pitchfork potential, or a constant-matrix two-step local model.

\paragraph{\emph{[Conditional Regime Dynamics].}}
Multi-step finite-$\eta$ dynamical or generalization transfer laws conditioned on explicit static regime parameters, active-shell coercivity, or population valley-coverage invariants.

\paragraph{\emph{[Full Trajectory Discharge].}}
Autonomous multi-step recursions iterated directly from $t = 0$ initial conditions without step-quantified trajectory hypotheses. This tier covers pure $B = 3$ mini-batch escape from general-$(m, d)$ parity saddles atop arbitrary background weights across monotone $\JMk{k_*}^{\mathrm{qm}}(0)$ activations (Theorem~\ref{thm:init-necessity-sufficiency}), \textbf{Main Theorem~I}\textup{(1)} (Theorem~\ref{thm:ch15-unfrozen-euler-ratchet}\textup{(1)}: phase-free, unfrozen $1 : 1$ equal-rate arrival from $t = 0$ on bias-free $2$-layer positively homogeneous $\JMk{3}$ cones, with part~\textup{(2)} under \emph{[Conditional Regime Dynamics]} and part~\textup{(3)} under \emph{[Unconditional Identity]}), \textbf{Main Theorem~II} (Theorem~\ref{thm:ch15-multimodal-power-folding}: data-blind Rademacher $2$-jet power amplification folding $2^P$ noisy zero-centroid pockets across curved $\JMk{k}$ activations with $(d, 2^P)$-free step-$0$ SNR dominance in $N = O\bigl(P(1 + \rho^2/R_U^2)\bigr)$ samples and Era-$1 \to$ Era-$2$ self-quenching handoff), and autonomous $t = 0$ epoch-partition discharge across bare biased depth-$L$ stacks, general $(N, C)$ valleys, and quasi-monotone $\JMk{k}^{\mathrm{qm}}$ activations in Theorem~\ref{thm:ch10-autonomous-m2-cesgd} (with Proposition~\ref{prop:ch15-non-vacuity-witness}\textup{(1)}; Proposition~\ref{prop:ch15-non-vacuity-witness}\textup{(2)}'s secant-agreement ally sits under \emph{[Conditional Regime Dynamics]}). It likewise covers $1 : 1$ equal-rate macroscopic-ball enclosure (Corollary~\ref{cor:ch16-equal-rate-macroscopic-enclosure}) and active-window arrival (Corollary~\ref{cor:ch18-active-window-sufficiency}), while modular compositions coupling Theorem~\ref{thm:ch10-autonomous-m2-cesgd} to layer-indexed spatial filters or stagewise spectrogram schedules (Corollary~\ref{cor:ch16-end-to-end-ratchet}, Theorem~\ref{thm:ch17-cylindrical-collapse}, Corollary~\ref{cor:ch17-pure-transverse-depth}, and Proposition~\ref{prop:ch17-spectral-search-collapse}) sit under \emph{[Conditional Regime Dynamics]}, and while Corollary~\ref{cor:ch16-multimodal-folding-enclosure} and Theorem~\ref{thm:ch17-xor-tree-staircase-boundary}\textup{(2)} compose Layer-$1$ folding with Main Theorem~I\textup{(2)} under \emph{[Conditional Regime Dynamics]} (paired with Theorem~\ref{thm:ch17-xor-tree-staircase-boundary}\textup{(1)}'s \emph{[Unconditional Identity]} binary XOR-tree impossibility). By contrast, multi-factor hierarchical $U_{\mathrm{low}}$ in Proposition~\ref{prop:ch17-multifactor-ambient-collapse} sits under \emph{[Conditional Regime Dynamics]}, while reduced local models such as Theorem~\ref{thm:ch10-coupled-bonding-holonomy} remain under \emph{[Local Normal Form]}.

Readers entering from a specific discipline may take direct paths after Chapter~\ref{sec:jet-algebra}, which directly powers Phase-$0$ contrast birth (Proposition~\ref{prop:ch15-phase-zero-birth}) and Part~III's second-jet commutator framing, while Chapter~\ref{sec:singular-filtration} supplies the singularity filtration, Metric Birth, and smooth inverse-metric obstruction taxonomy. Differential geometers can follow Chapters~\ref{sec:singular-filtration}, \ref{sec:ratchet-flow-semigroup}--\ref{sec:hyperbolic-coupled-chapter}, and~\ref{sec:antilazy-ratchet-metric}. Harmonic analysts can follow Chapters~\ref{sec:ch1}--\ref{sec:data-scaling} and~\ref{sec:ratchet-enclosure-chapter}--\ref{sec:necessity-sufficiency}, while optimization theorists can follow Chapters~\ref{sec:ratchet-flow-semigroup}--\ref{sec:necessity-sufficiency} and~\ref{sec:contagion-infinity}--\ref{sec:part5-scale-native-positioning}.

%% file: chapters/ch01b_scale_native_analysis/index.tex
\section{Finite-Scale Compass}
\label{sec:scale-native-analysis}

\emph{Scale-Native Analysis} studies finite-step and kink-native effects that vanish in continuum limits---not by bounding them away with triangle inequalities as disposable remainders, but by expressing them through exact identities that expose their underlying algebraic structure, and letting order inequalities carve out the intrinsic cones and polytopes on which they act. Built for discrete systems at finite $(m, L, T, N, \eta, h)$, it carries multi-point activation differences $\Delta_h^{(k)}\sigma$, quadratic cup-product Carry, skew holonomy, rational Schur heights, and integer subset counts as first-class state variables. Placed at the opening of \textbf{Book~I} (\emph{Jet Geometry and Ratchet Flow: Finite-Scale Theory of Neural Generalization}, Chapters~\ref{sec:intro}--\ref{sec:necessity-sufficiency}) as a conceptual compass, this chapter previews the framework's three algebraic vessels, states its constructive Limit-Purge discipline and five interlocking primitives, and maps the four-tier foundations linking Book~I's Parts~I--IV to \textbf{Book~II} (\emph{Scale-Native Analysis: Cochain Carry, Borel Cones, and Operating Polytopes}, Chapters~\ref{sec:contagion-infinity}--\ref{sec:part5-scale-native-positioning}), which later develops those vessels as a domain-independent mathematical toolkit and records Book~I as their primary neural realization.

\paragraph{Why a scale-native vocabulary.}
A reader encountering terms such as \emph{Scale-Native Analysis}, \emph{Carry}, \emph{Ratchet Flow}, \emph{Borel--Schur heights}, and \emph{Operating Polytopes} may naturally ask why this monograph does not simply write in the established vocabulary of \emph{Taylor remainders}, \emph{discretization errors}, \emph{non-asymptotic bounds}, and \emph{perturbed flows}. The reason is structural rather than stylistic: conventional analytical nouns embed a built-in hierarchy in which a smooth, reversible, isotropic continuum is the primary signal and finite-scale deviations are residual error categories to be crushed with triangle inequalities and discarded. The moment $|\Delta f \cdot \Delta g| \le C\eta^2$ pushes $\Delta f \cdot \Delta g$ into a \emph{remainder} or \emph{discretization error} bin, its sign, its exact bilinear $2$-cocycle composition law---splitting orthogonally into symmetric variance rectification ($\Sym$) and skew batch-order holonomy ($\Skew$)---and unipotent Borel shear cancellation are all destroyed. Once a finite regime is framed merely as a \emph{non-asymptotic bound}, finite scale is still treated as an incomplete approach toward a limit rather than a compact interior \emph{Operating Polytope} whose mechanism vanishes when any wall is sent to $0$ or $\infty$. And once discrete learning updates are described as a \emph{perturbed flow}, the determinant phase transition from a reversible group ($\det = 1$) to an inverse-free cone compression semigroup (\emph{Ratchet Flow}, $\det = 1 - s^2 \in (0, 1)$) disappears. Just as algebraic geometry introduced \emph{schemes} because the vocabulary of reduced \emph{varieties} discards nilpotents ($\varepsilon^2 \neq 0$) at the outset, these terms carve out the minimal conceptual units across which finite-scale identities and cone inequalities close without loss.

\subsection{Three Algebraic Vessels of Finite Scale}
\label{sec:sna-why-finite}

Classical applied mathematics excels on macroscopic continua---gases with $10^{23}$ molecules, smooth planetary trajectories, and ergodic thermal baths---where small parameters ($m^{-1}$, $\eta$, $t^{-1}$) play no structural role in the observable of interest. Digital neural networks operate in the opposite regime. Built from finite matrix products, piecewise switches, and finite-step subtractions at finite operational scales ($m \sim 10^2\text{--}10^3$, $\eta \sim 10^{-2}\text{--}10^{-1}$, and finite depth $L$), they possess no pre-discretization continuum: the very parameters sent to zero in classical asymptotics \emph{are} the computational mechanism.

At finite width, antisymmetric unit splits realize centered second differences~\eqref{eq:intro-chain} and keep $1/k$ redundant-fiber granularity and $O(m^{-1/2})$ pullback seeds intact, whereas $1/\sqrt{m}$ NTK limits freeze $D\Phi_\theta$ and $1/m$ mean-field or $\mu$P limits \cite{arXiv:1804.06561,arXiv:1805.00915,arXiv:2011.14522} replace discrete outlier sparsity with continuous densities. At finite step size, $O(\eta^2)$ terms supply two-batch holonomy escape from exact symmetry, the $2/\eta$ Nyquist stability wall, and irreversible $(1 - s^2)$ contraction, all erased when an epoch is averaged into a continuum flow $\dot{x} = F(x)$. At finite horizon, convex margin losses self-quench once margins open instead of relaxing toward a stationary Gibbs measure, while extraction of shared task structure without memorizing private noise has no equilibrium twin.

Scale-Native Analysis addresses these phenomena directly through \textbf{three algebraic vessels}, developed in full generality in Book~II:
\begin{enumerate}[label=\textup{(\roman*)},leftmargin=2.2em,itemsep=3pt]
  \item \emph{Simplicial Carry cochains and the $\Sym \oplus \Skew$ cup-product split \textup{(Chapter~\ref{sec:contagion-infinity})}.} In place of infinitesimal derivations obeying the continuous Leibniz rule, finite transitions compose in the step-$2$ Carry cochain group $(a, A) \star (b, B) = (a + b,\, A + B + a \otimes b)$ over any commutative ring. Its exact cup-product term splits orthogonally over any ordered field into a symmetric rectification channel ($\Sym$: dipole second-jet Carry, curvature damping, and stability walls) and a skew-symmetric holonomy channel ($\Skew$: discrete L\'evy area and batch-order saddle escape), while 1-cochain interval evaluations $\bar{S}_{\mathrm{sym},\sigma,h}(z) = (\sigma(z+h)-\sigma(z-h))/(2h)$ pair directly with finite intervals $[z-h, z+h]$ across activation kinks.
  \item \emph{Ordered-field split-Borel--Schur algebra and $(1 - s^2)$ causal cone compression semigroups \textup{(Chapter~\ref{sec:part5-scale-native-positioning})}.} In place of orthogonal spectral diagonalization $O(r)$---which fails without completeness or radicals---and reversible Lorentz-type groups ($\det = 1$), hierarchical coarse-to-fine interference forms the unipotent radical $U(r, \mathbb{F})$ of the split solvable Borel group $B(r, \mathbb{F}) = T(r, \mathbb{F}) \ltimes U(r, \mathbb{F})$. Sequential Schur heights $S_k(G) = \Delta_k(G)/\Delta_{k-1}(G)$ annihilate $U(r, \mathbb{F})$ identically, yielding rational $LDL^\top$ sum-of-squares certificates and polynomial Matrix AM--GM floors strictly over any ordered field $\mathbb{F}$. Dynamically, finite discrete coupled steps $r(s) = I_2 + s\sigma_x$ ($0 < s < 1$) contract $w^2 - a^2$ by $\det = 1 - s^2 \in (0, 1)$, generating an irreversible causal cone compression semigroup distinct from the reversible rational Cayley Lorentz group $SO^+(1, 1, \mathbb{F})$.
  \item \emph{Finite operating polytopes and Farkas recession cones \textup{(Chapter~\ref{sec:finite-operating-windows})}.} In place of boundary limits at $0$ or $\infty$, positive scales lift to log-tropical coordinates $u_i = \log x_i$, where power-law walls become linear half-spaces enclosing a compact interior operating polytope $P$ (Figure~\ref{fig:infogeo-contagion}\textup{(a)}). Classical asymptotic regimes---NTK, mean-field, Neural-ODE, and gradient flow---appear cleanly as tropical boundary degenerations produced by deleting a polytope wall and sliding along an unbounded ray in the recession cone $\mathrm{rec}(P) = \ker A \cap \{C v \le 0\}$.
\end{enumerate}

Perturbative finite-step programs---such as backward-error modified ODEs and $1/m$ cumulant expansions \cite{hairer2006geometric,arXiv:2009.11162,smith2021origin,arXiv:2106.10165}---still expand around a smooth continuum trajectory. Inside the three vessels above, no continuum anchor is posited: kinks resolve directly into exact tent kernels, finite $\eta > 0$ supplies cone-locking teeth, active coarse blocks form safe Schur denominators, and fractional expected counts below one neuron represent literal integer zero.

\subsection{The Limit-Purge Principle and Two Finite-Scale Rules}
\label{sec:sna-two-principles}

Because classical calculus recovers cleanly as the abelianization quotient $\pi_{\mathrm{ab}}$ that forgets $\{0\} \times M^{\otimes 2}$, \emph{the Limit-Purge Principle} is neither a syntactic taboo against real numbers nor philosophical finitism. It is the constructive discipline of refusing abelianization and tropical boundary degenerations wherever competing mechanisms cross singular strata. A three-way boundary keeps the role of every mathematical tool transparent:
\begin{enumerate}[label=\textup{(\alph*)},leftmargin=2.2em,itemsep=2pt]
  \item \emph{Ambient codomain completeness \textup{(retained)}.} The real field $\mathbb{R}$, elementary $\exp/\log$ functions, finite-dimensional linear algebra, and Borel test expectations $\mathbb{E}_\pi$ remain available cleanly at the outer loss, smooth-activation, and test-distribution interfaces.
  \item \emph{Infinite-far vanishing clauses \textup{(replaced by finite cutoffs)}.} Qualitative tail statements as $R \to \infty$ or $M \to \infty$ are replaced in core axioms (Definitions~\ref{def:intro-jet-mother} and~\ref{def:bregman-margin-loss-class}) by single-cutoff finite-window ratio inequalities evaluated at explicit scales ($Z_{\mathrm{cut}}$, $M_{\mathrm{cap}}$), paired with computable moduli across target-accuracy families (Proposition~\ref{thm:part5-finite-window-separation}).
  \item \emph{Abelianization and boundary degenerations on singular strata \textup{(excluded)}.} Passing machine or algorithm parameters $(\eta, h, \delta \to 0;\; m, L \to \infty)$ across singular strata ($\ker D\Phi_\theta \neq 0$, activation kinks, zero-centroid saddles) acts as the forgetful homomorphism $\pi_{\mathrm{ab}}$ ($\mathcal{P}_{\mathrm{lim}}$) that crushes second-slot Carry to zero and fails to commute with exit from the singular locus (Proposition~\ref{thm:part5-forgetful-projection-noncomm}). Hypothesis-space uniform suprema over $\Theta$ are similarly replaced by pathwise macro-valley bounds.
\end{enumerate}
Two concise rules summarize this discipline throughout Books~I--II:

\begin{enumerate}[label=\textbf{Principle~\arabic*.},leftmargin=6.2em,itemsep=4pt,align=left]
  \item \emph{Macroscopic finiteness.} System scales $m, L, T, N, M$ remain finite and explicit in core proofs. Ambient expectations enter cleanly across a dimensionless cut decoupled from parameter motion (Theorem~\ref{thm:5-1-contagion}\textup{(3)}), never through $m \to \infty$ NTK or mean-field/$\mu$P limits.
  \item \emph{Microscopic fidelity.} Infinitesimal limits ($h \to 0$, $\eta \to 0$, vanishing Taylor radii $r \to 0$) appear only where they agree with finite-scale discrete algebra---such as smooth regular-stratum comparisons---never where they erase discrete Carry, nonsmooth kinks, the $2/\eta$ stability ceiling, $(1 - s^2)$ contraction, or finite-step holonomy.
\end{enumerate}

Keeping both depth ($\ell \mapsto \ell + 1$) and training time ($t \mapsto t + 1$) strictly discrete delivers two direct payoffs. Every theorem records explicit dependence on observable finite tuples $(m, L, T, N, \eta, h)$, and both axes share the exact same algebraic structure, letting spatial propagation and temporal learning unite under one compositional Ratchet Flow (Part~III). Whenever competing clocks such as linear drift $\eta T$ and quadratic birth $\eta^2 T$ share an interior Operating Window, preserving both principles at every coupled link keeps the entire safe-denominator chain away from the tropical boundary (Theorem~\ref{thm:5-1-contagion}, Proposition~\ref{thm:3-6-separation}). As Chapter~\ref{sec:part5-scale-native-positioning} verifies across the monograph's proofs, this discipline isolates an ordered-field Borel--Schur core that holds over arbitrary linear ordered fields without real completeness or square roots.

\subsection{Triangularization and Five Irreducible Primitives}
\label{sec:sna-five-primitives}

The operational motto of Scale-Native Analysis is simple: \textbf{classical theory diagonalizes; Scale-Native theory triangularizes.} Where continuum arguments invoke laws of large numbers to orthogonalize $G_{CF} \to 0$, invert global metrics $G_F^{-1}$, and diagonalize operators over $\mathbb{R}$ or $\mathbb{C}$, a singular finite network replaces diagonalization with \emph{sequential Schur triangularization}---rational $LDL^\top$ elimination along an ordered coarse-to-fine flag. The block-Schur quotient $S_{F|C}(G) := G_{FF} - G_{FC} G_{CC}^{-1} G_{CF}$ ($G_{FC} = G_{CF}^\top$, abbreviated $S_F(G)$ when $C$ is fixed) cancels finite-$m$, finite-$N$ cross-interference $G_{CF} \neq 0$ identically and annihilates upstream Dinh scales $A_C$ and unipotent Borel shears $M_{CF}$ under $G' = B^\top G B$, $B^\top = \bigl(\begin{smallmatrix} A_C^\top & 0 \\ M_{CF}^\top & A_F^\top \end{smallmatrix}\bigr)$, yielding $S_{F|C}(G') = A_F^\top S_{F|C}(G) A_F$.

Because $S_{F|C}(G)$ divides solely by the already-open coarse block $G_{CC}^{-1}$, a newly birthing mode $F(t) = t V_2$ ($G_{CC} \succ 0$, $V_2 \notin \im C$) grows smoothly as $t^2 S_{F|C}(G(1))$ across $t = 0$, whereas $G_{FF}(t)^{-1}$ and the Moore--Penrose pseudoinverse diverge as $t^{-2}$. Every step closes strictly in $\{+, -, \times, \div\}$ and recovers volume $\det G = \prod_{k=1}^r S_k(G)$ for polynomial Matrix AM--GM floors. Table~\ref{tab:scale-native-primitives} organizes the monograph's arguments into five irreducible primitives spanning three acts and their general algebraic foundation.

\begin{table}[!ht]
\centering
\small
\setlength{\tabcolsep}{6pt}
\renewcommand{\arraystretch}{1.32}
\caption{Five irreducible primitives of Scale-Native Analysis across the monograph.}
\label{tab:scale-native-primitives}
\begin{tabular}{@{}>{\raggedright\arraybackslash}p{0.28\textwidth}>{\raggedright\arraybackslash}p{0.29\textwidth}>{\raggedright\arraybackslash}p{0.36\textwidth}@{}}
\toprule
Primitive & Core Object & Act \& Location \\
\midrule
1.\ Finite-difference jets and Carry & $\Delta_h^{(k)}$, $\JMk{k}$, $T^{(2)}$ ($\Sym, \Skew$) & Where --- Parts~I--II, Book~II (Chs.~\ref{sec:jet-algebra}--\ref{sec:singular-filtration}, \ref{sec:ch2}, \ref{sec:contagion-infinity}) \\
\addlinespace[3.5pt]
2.\ Orthogonal splits and Schur quotients & $AB = 0$, $V^\top H_\perp = 0$, $S_{F|C}(G)$ & Where / How --- Parts~I--III, Book~II (Chs.~\ref{sec:singular-filtration}--\ref{sec:ch2}, \ref{sec:ratchet-flow-semigroup}, \ref{sec:part5-scale-native-positioning}) \\
\addlinespace[3.5pt]
3.\ Data Laplacian and $D_{\mathrm{Lap}}$ & $L_U$, $\mathcal{E}_{\mathrm{DAG}}$, $D_{\mathrm{Lap}} \in [0, 1]$ & Where / Why --- Parts~II, IV (Chs.~\ref{sec:ch1}, \ref{sec:data-scaling}, \ref{sec:ratchet-enclosure-chapter}--\ref{sec:necessity-sufficiency}) \\
\addlinespace[3.5pt]
4.\ Space--time Ratchet morphism & Spatial $\ell \mapsto \ell + 1$; temporal $t \mapsto t + 1$ & How / Why --- Parts~III--IV (Chs.~\ref{sec:ratchet-flow-semigroup}--\ref{sec:necessity-sufficiency}) \\
\addlinespace[3.5pt]
5.\ Four algebraic structures of Scale-Native Analysis & Carry cochains, $\mathrm{rec}(P)$, $B(r, \mathbb{F})$, $(1 - s^2)$ cone semigroup & Foundations --- Book~II (Chs.~\ref{sec:contagion-infinity}--\ref{sec:part5-scale-native-positioning}) \\
\bottomrule
\end{tabular}
\end{table}

These five primitives interlock as one \emph{safe-denominator cascade}. Discrete jets $\Delta_h^{(k)}\sigma \in \JM$ (Definition~\ref{def:intro-jet-mother}), quadratic Carry cochains (Definition~\ref{def:half-adder-group}), and skew mini-batch holonomy birth new signal inside the singular numerator. Space--time Ratchet morphisms (Definition~\ref{def:ratchet-metric-flow}) and Bregman--margin self-quenching past $M_{\mathrm{cross}}$ (Theorem~\ref{thm:ch10-bregman-margin-loss}) lock newly opened modes positive-definite inside causal compression cones while damping resolved coarse margins. Block-Schur quotients $S_{F|C}(G)$ promote each locked mode into a safe denominator $G_{CC}^{-1}$ that strips Dinh gauges and unipotent Borel shears across dual Plancherel and Data-Laplacian shells ($L_U, D_{\mathrm{Lap}} \in [0, 1]$, Definition~\ref{def:tree-like-data-dag}). Tropical operating polytopes and the Limit-Purge Principle (Section~\ref{sec:sna-two-principles}, Chapters~\ref{sec:contagion-infinity}--\ref{sec:finite-operating-windows}) keep competing drift and Carry clocks strictly inside the compact interior where none of these gears degenerate.

\subsection{Modular Foundations and Concrete Realization}
\label{sec:sna-worked-instance}

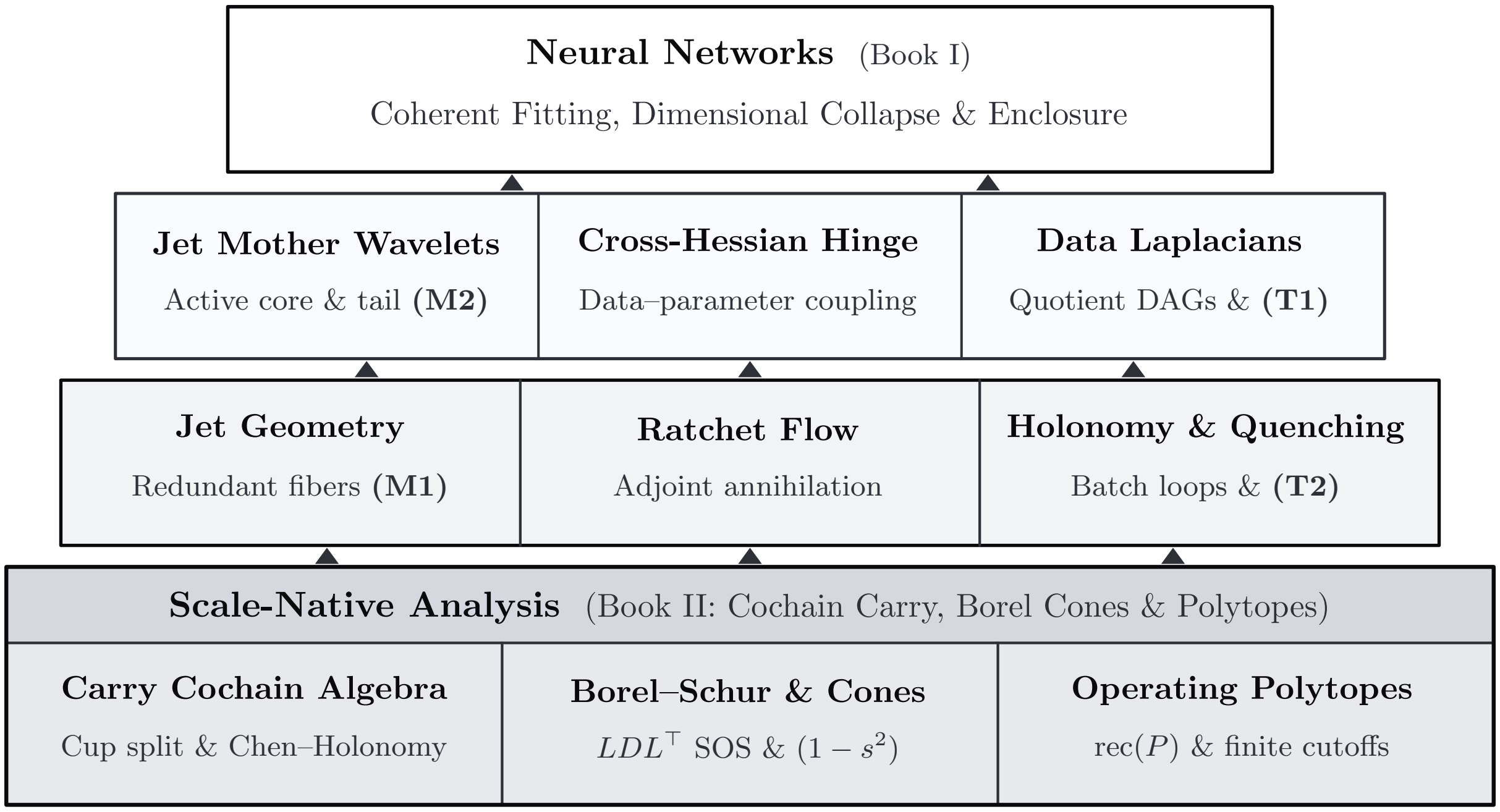
\begin{figure}[!hb]
\centering
\resizebox{\textwidth}{!}{\input{figures/fig0b_layered_architecture.tex}}
\vspace{-4pt}
\caption{Four-tier modular foundation linking \textbf{Book~II} (\emph{Scale-Native Analysis}, Chapters~\ref{sec:contagion-infinity}--\ref{sec:part5-scale-native-positioning}) to \textbf{Book~I} (\emph{Jet Geometry and Ratchet Flow}, Parts~I--IV): at the base, Book~II supplies four general algebraic structures (Carry cochains, finite operating polytopes, split-Borel--Schur invariants, and causal cone compression semigroups); Tier~2 builds model-independent \emph{Jet Geometry}~\textup{(\textbf{M1})}, \emph{Ratchet Flow}, and mini-batch holonomy / Bregman self-quenching~\textup{(\textbf{T2})}; Tier~3 couples localized \emph{Jet Mother Wavelets}~\textup{(\textbf{M2})} and \emph{Data Laplacians}~\textup{(\textbf{T1})} across the Cross-Hessian Hinge; and Tier~4 realizes end-to-end feature learning, dimensional collapse, and unseen-test \emph{Ratchet Enclosure}.}
\label{fig:layered-modular-architecture}
\end{figure}

\textbf{Book~I} (\emph{Jet Geometry and Ratchet Flow}, Parts~I--IV following Chapters~\ref{sec:intro}--\ref{sec:scale-native-analysis}) establishes the finite-scale theory of neural generalization up through \emph{Ratchet Enclosure}, and simultaneously serves as a complete neural realization of the domain-independent algebra formalized in \textbf{Book~II} (\emph{Scale-Native Analysis}, Chapters~\ref{sec:contagion-infinity}--\ref{sec:part5-scale-native-positioning}). As summarized in Figure~\ref{fig:layered-modular-architecture}, the theory forms a four-tier stacked foundation rising from domain-independent algebraic structures at the base to emergent neural phenomena at the apex:
\begin{itemize}[leftmargin=2.0em,itemsep=1pt,topsep=4pt]
  \item \emph{Mathematical foundation (Chapter~\ref{sec:scale-native-analysis} \& Book~II):} Cochain Calculus and Carry--Holonomy Duality (Chapter~\ref{sec:contagion-infinity}), Finite Operating Polytopes (Chapter~\ref{sec:finite-operating-windows}), and ordered-field Split-Borel--Schur Algebra together with Causal Cone Compression Semigroups (Chapter~\ref{sec:part5-scale-native-positioning}) supply four self-contained algebraic structures independent of deep learning.
  \item \emph{Model-independent core engines (Parts~I \& III):} Spatial \emph{Jet Geometry} under redundant-fiber structure~\textup{(\textbf{M1})} (Chapters~\ref{sec:jet-algebra}--\ref{sec:singular-filtration}) and dynamical \emph{Ratchet Flow} under self-quenching Bregman--margin updates~\textup{(\textbf{T2})} (Chapters~\ref{sec:ratchet-flow-semigroup}--\ref{sec:hyperbolic-coupled-chapter}) instantiate those algebraic engines without fixing specific activation formulas or data domains.
  \item \emph{Activation and data interfaces (Part~II):} \emph{Jet Mother Wavelets} ($\JMk{k}$, \textup{(\textbf{M2})}) and \emph{Data Laplacians} ($L_U, D_{\mathrm{Lap}}$, \textup{(\textbf{T1})}) couple the core engines to concrete activations ($\tanh, \mathrm{ReLU}, \mathrm{SiLU}, \mathrm{GELU}, \mathrm{Mish}$) and data geometries (manifolds, graphs, hierarchical DAGs).
  \item \emph{Concrete realization and emergent phenomena (Part~IV):} Multilayer networks combine all three lower strata (Chapters~\ref{sec:hinge-optimize}--\ref{sec:necessity-sufficiency}), culminating in \textbf{Main Theorem~I} (Theorem~\ref{thm:ch15-unfrozen-euler-ratchet}: unconditional $1:1$ equal-rate closure on $2$-layer positively homogeneous $\JMk{3}$ cones, conditional cone-invariant depth-$L$ multiclass closure, and the sharp $(1 + \Lambda_{\mathrm{goal}})^{-2}$ bounded-activation ceiling) and \textbf{Main Theorem~II} (Theorem~\ref{thm:ch15-multimodal-power-folding}: autonomous $2^P \to C$ zero-centroid pocket folding in $N = O\bigl(P(1 + \rho^2/R_U^2)\bigr)$ samples). Composing these trajectories with macro-valley Borel \emph{Ratchet Enclosure} (Theorem~\ref{thm:ch10-unseen-test-generalization}, Corollaries~\ref{cor:ch16-end-to-end-ratchet}--\ref{cor:ch16-equal-rate-macroscopic-enclosure}) yields three-stage dimensional collapse up to the sharp Stage-$2$ staircase-versus-XOR-tree boundary (Theorem~\ref{thm:ch17-xor-tree-staircase-boundary}).
\end{itemize}
Because each tier depends only on the strata beneath it, adapting the framework to a new activation family, data geometry, or discrete dynamical system requires verifying only the corresponding interface axioms without reproving the lower algebraic core. Part~I now opens the technical construction of Book~I by building discrete second-jet algebra on parameter space (Chapter~\ref{sec:jet-algebra}).

%% file: figures/fig0b_layered_architecture.tex
\begingroup
\linespread{1.0}\selectfont\normalfont\normalsize
\setlength{\unitlength}{1pt}%
\setlength{\parindent}{0pt}%
\definecolor{ink}{rgb}{0.04,0.04,0.05}%
\definecolor{slate}{rgb}{0.18,0.19,0.22}%
\definecolor{muted}{rgb}{0.24,0.25,0.28}%
\providecommand{\partsc}[1]{}\renewcommand{\partsc}[1]{{\small\color{slate}P{\scriptsize\kern0.05em A\kern0.05em R\kern0.05em T}~#1}}%
\providecommand{\partch}[1]{}\renewcommand{\partch}[1]{{\scalebox{0.90}{\small\itshape\color{slate} #1}}}%
\providecommand{\partnm}[1]{}\renewcommand{\partnm}[1]{{\small\bfseries\color{ink} #1}}%
\providecommand{\ptitle}[2]{}\renewcommand{\ptitle}[2]{{\small\textbf{(#1)}\ \textit{#2}}}%
\providecommand{\flbl}[1]{}\renewcommand{\flbl}[1]{{\small #1}}%
\providecommand{\fbf}[1]{}\renewcommand{\fbf}[1]{{\small\bfseries #1}}%
\providecommand{\fit}[1]{}\renewcommand{\fit}[1]{{\scalebox{0.90}{\small\itshape\color{slate} #1}}}%
\providecommand{\axlbl}[1]{}\renewcommand{\axlbl}[1]{{\footnotesize\color{slate} #1}}%
\providecommand{\fsm}[1]{}\renewcommand{\fsm}[1]{{\footnotesize #1}}%
\providecommand{\fsmbf}[1]{}\renewcommand{\fsmbf}[1]{{\footnotesize\bfseries #1}}%
\vbox to 256.00bp{\hbox to 456.00bp{\color{ink}%
  \begin{picture}(456.00,256.00)(0,0)%
    \put(0,0){\includegraphics[width=456.00bp,height=256.00bp]{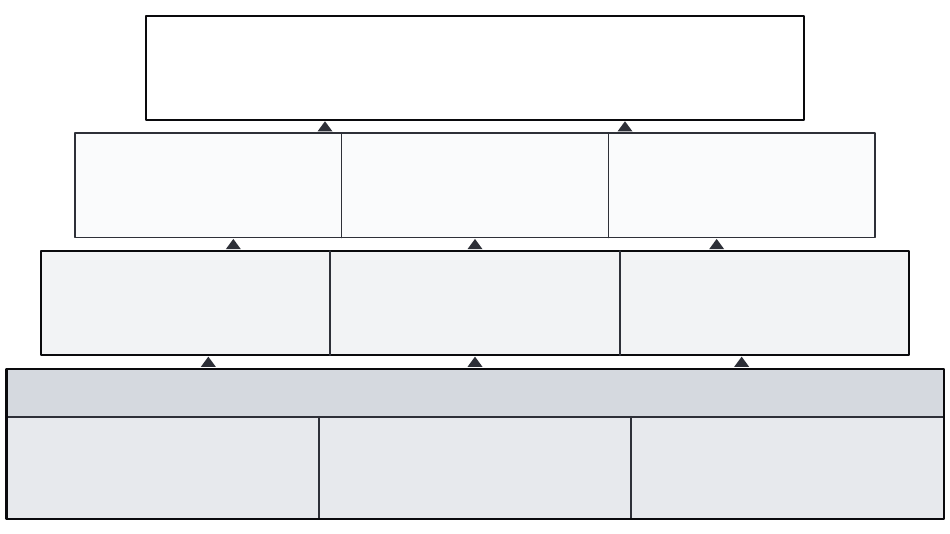}}%
    \put(78.00,232.00){\parbox{300.00bp}{\centering {\normalsize\bfseries Neural Networks}\ \ {\footnotesize\color{slate}(Book I)}}}
    \put(77.00,213.50){\parbox{302.00bp}{\centering {\small\color{slate}Coherent Fitting, Dimensional Collapse \& Enclosure}}}
    \put(39.00,175.00){\parbox{122.00bp}{\centering {\small\bfseries Jet Mother Wavelets}}}
    \put(39.00,157.00){\parbox{122.00bp}{\centering {\footnotesize\color{slate}Active core \& tail \textbf{(M2)}}}}
    \put(167.00,175.00){\parbox{122.00bp}{\centering {\small\bfseries Cross-Hessian Hinge}}}
    \put(167.00,157.00){\parbox{122.00bp}{\centering {\footnotesize\color{slate}Data--parameter coupling}}}
    \put(295.00,175.00){\parbox{122.00bp}{\centering {\small\bfseries Data Laplacians}}}
    \put(295.00,157.00){\parbox{122.00bp}{\centering {\footnotesize\color{slate}Quotient DAGs \& \textbf{(T1)}}}}
    \put(22.50,118.50){\parbox{133.00bp}{\centering {\small\bfseries Jet Geometry}}}
    \put(22.50,100.50){\parbox{133.00bp}{\centering {\footnotesize\color{slate}Redundant fibers \textbf{(M1)}}}}
    \put(161.50,118.50){\parbox{133.00bp}{\centering {\small\bfseries Ratchet Flow}}}
    \put(161.50,100.50){\parbox{133.00bp}{\centering {\footnotesize\color{slate}Adjoint annihilation}}}
    \put(300.50,118.50){\parbox{133.00bp}{\centering {\small\bfseries Holonomy \& Quenching}}}
    \put(300.50,100.50){\parbox{133.00bp}{\centering {\footnotesize\color{slate}Batch loops \& \textbf{(T2)}}}}
    \put(13.00,64.00){\parbox{430.00bp}{\centering {\normalsize\bfseries Scale-Native Analysis}\ \ {\small\color{slate}(Book II: Cochain Carry, Borel Cones \& Polytopes)}}}
    \put(6.00,39.00){\parbox{144.00bp}{\centering {\small\bfseries Carry Cochain Algebra}}}
    \put(6.00,21.50){\parbox{144.00bp}{\centering {\footnotesize\color{slate}Cup split \& Chen--Holonomy}}}
    \put(156.00,39.00){\parbox{144.00bp}{\centering {\small\bfseries Borel--Schur \& Cones}}}
    \put(156.00,21.50){\parbox{144.00bp}{\centering {\footnotesize\color{slate}$LDL^\top$ SOS \& $(1-s^2)$}}}
    \put(306.00,39.00){\parbox{144.00bp}{\centering {\small\bfseries Operating Polytopes}}}
    \put(306.00,21.50){\parbox{144.00bp}{\centering {\footnotesize\color{slate}$\mathrm{rec}(P)$ \& finite cutoffs}}}%
  \end{picture}\hss}\vss}%
\endgroup

%% file: chapters/ch02_second_jet_algebra/index.tex
\section{Discrete Jet Algebra}
\label{sec:jet-algebra}

Two everyday realities of practical neural network training resist classical smooth manifold calculus. First, actual gradient updates do not glide infinitesimally within a single differentiable coordinate chart: a macroscopic parameter step routinely crosses the nonsmooth kinks or steep transition bands of its nonlinearities, where classical second derivatives jump discontinuously or fail to exist altogether. Second, whenever parallel hidden units share a common coarse representation---either near an exact unit-permutation symmetry locus or after Ratchet Flow has elevated their coherent mean above internal dispersion (Section~\ref{sec:intro-four-act})---perturbing twin units in opposite directions $(+\delta, -\delta)$ produces zero first-order change in the represented function. To any first-order tangent metric, nothing has moved; yet at second order those opposite perturbations rectify constructively and pry open a new feature direction.

Approximating the network by smooth local Taylor polynomials or passing to continuum step-size and infinite-width limits removes the technical obstacle only by erasing the phenomenon itself. To calculate what an actual network does across kinks and rank-drop fibers, we need an exact, smoothness-free second-order algebra of composition operating directly at finite step scale.

This chapter builds that foundational algebraic engine in four steps. Section~\ref{sec:jet-discrete-fdb} resolves composition across nondifferentiable kinks by introducing a virtual affine parallelogram vertex and an exact chord secant, yielding a zero-remainder discrete second-order composition identity. Section~\ref{sec:jet-depth-collapse} shows why composing $L$ nonlinear layers at order $n = 2$ never explodes into a branching combinatorial tree, collapsing instead into an exact $L$-channel additive sum. Section~\ref{sec:jet-half-adder} replaces commutative vector addition with the non-abelian step-$2$ Carry cochain group $T^{(2)}(V)$, modeled intuitively on a binary half-adder, whose quadratic Carry slot splits orthogonally into symmetric unit-splitting rectification and antisymmetric mini-batch holonomy. Section~\ref{sec:jet-porteous-ratchet} applies second-jet composition to a composite training loss $L = \ell \circ \Phi$, explaining how a coordinate-dependent remainder promotes at in-stage stationarity to the intrinsic kernel-fiber second-order escape tensor and acts as a one-way stage ratchet. Projecting the second-jet Carry onto the cokernel of the active first-order image $I_1$ as a cokernel--Schur quotient (Figures~\ref{fig:jet-and-filtration} and~\ref{fig:schur-safe-denominator}) avoids global $G_F^{-1}$ inversion across $\ker D\Phi_\theta \neq 0$, birthing the singular numerator that Part~III's Ratchet Flow locks into a safe Schur denominator.

\begin{example}[Running Example (Part~I): Two-Unit $\JMk{3}$ Kink Carry]
\label{ex:part1-kronecker-carry}
Returning to Section~\ref{sec:intro-jet}'s twin-unit block~\eqref{eq:intro-concrete-block}--\eqref{eq:intro-chain}---the running compass threading Parts~I--IV---specialize to $d = 1$, $a = 1$, $w_1 = w_2 = 1$, and the canonical unit-kink $\JMk{3}$ ramp $\sigma = \phi_+$ ($\phi_+(x) := \max(x, 0)$), duplicating $f_0(x) = \phi_+(x)$ into two identical bias-shifted units,
\[
  \Phi(a_1, a_2, b_1, b_2)(x)
  \;:=\; a_1\,\phi_+(x + b_1) + a_2\,\phi_+(x + b_2),
\]
at $\theta_0 = (\tfrac{1}{2}, \tfrac{1}{2}, 0, 0)$, so that $\Phi(\theta_0)(x) = \phi_+(x)$ identically. Fix finite steps $h > 0$ and $\delta \neq 0$, and take the twin-amplitude perturbation $u_a = (+\delta, -\delta, 0, 0)$ and twin-bias perturbation $u_b = (0, 0, +h, -h)$. Three lines of arithmetic expose the core mechanism of Part~I without taking a single derivative:
\begin{enumerate}[label=\textup{(\arabic*)},leftmargin=2em,itemsep=2pt]
  \item \emph{Kronecker duplication creates a tangent kernel ($u_a \in K_1$).}
  For every $x \in \mathbb{R}$,
  $\delta_{u_a}\Phi(\theta_0)(x) = (\tfrac{1}{2}+\delta)\phi_+(x) + (\tfrac{1}{2}-\delta)\phi_+(x) - \phi_+(x) = 0$.
  Hence $\delta_{u_a}\Phi(\theta_0) \equiv 0$ (placing $u_a \in K_1^{(h)} = \ker J_h^{+,\mathcal{B}}(\theta_0)$, and $u_a \in K_1 = \ker D\Phi_{\theta_0}$ away from the kink), and every first-order tangent metric is blind along $u_a$.
  \item \emph{A finite bias step births a compactly supported hat wavelet.}
  \begin{align*}
    \delta_{u_b}\Phi(\theta_0)(x)
    &\;=\; \tfrac{1}{2}\bigl(\phi_+(x + h) - 2\,\phi_+(x) + \phi_+(x - h)\bigr) \\
    &\;=\; \tfrac{1}{2}\,\Delta_h^{(2)}\phi_+(x - h)
    \;=\; \tfrac{1}{2}\max(h - |x|,\, 0),
  \end{align*}
  a triangle (hat) wavelet supported on $[-h, h]$ of peak height $h/2$ at $x = 0$. It vanishes identically on $|x| \ge h$---and the pointwise derivative $D\Phi_{\theta_0}(u_b)(x) = \tfrac{h}{2}\mathbf{1}_{x>0} - \tfrac{h}{2}\mathbf{1}_{x>0} = 0$ vanishes at every $x \neq 0$ (while failing to exist at $x = 0$). Only a finite step straddling the kink reveals it.
  \item \emph{The mixed finite Carry breaks out of the duplicated fiber.}
  Since $\Phi(\theta_0 + u_a) = \Phi(\theta_0)$,
  \begin{align*}
    \delta^2_{u_a, u_b}\Phi(\theta_0)(x)
    &\;=\; \delta\bigl(\phi_+(x + h) - \phi_+(x - h)\bigr) \\
    &\;=\;
    \begin{cases}
      0, & x \le -h,\\
      \delta(x + h), & |x| \le h,\\
      2\delta h, & x \ge h,
    \end{cases}
  \end{align*}
  a bounded ramp rising from $0$ to $2\delta h$ across width $2h$. In the exact decomposition
  \[
    \delta_{u_a + u_b}\Phi(\theta_0)
    \;=\; \delta_{u_a}\Phi(\theta_0) + \delta_{u_b}\Phi(\theta_0) + \delta^2_{u_a, u_b}\Phi(\theta_0),
  \]
  this Carry slot supplies the new asymmetric direction missed by both first-order tangents.
\end{enumerate}
\end{example}

\input{chapters/ch02_second_jet_algebra/s01_discrete_fa_di_bruno_identity}
\input{chapters/ch02_second_jet_algebra/s02_order_multilayer_collapse}
\input{chapters/ch02_second_jet_algebra/s03_half_adder_group}
\input{chapters/ch02_second_jet_algebra/s04_porteous_tensor_stage_ratchet}

%% file: chapters/ch02_second_jet_algebra/s01_discrete_fa_di_bruno_identity.tex
\subsection{Discrete Second-Order Composition Identity}
\label{sec:jet-discrete-fdb}

Why does the second finite difference of a composite layer $f \circ g$ fail to factor directly into the second difference of $f$ and the second difference of $g$? Suppose a lower map $g : U \to V$ feeds an upper map $f : V \to W$, and we probe $f \circ g$ across the four corners of a finite input parallelogram $\{x,\, x + u,\, x + v,\, x + u + v\} \subset U$. If $g$ were affine, it would carry that input parallelogram onto a genuine parallelogram in the intermediate space $V$, landing at the affine fourth corner
\[
  \tilde{y}_{11} \;:=\; g(x + u) + g(x + v) - g(x).
\]
Because $g$ is nonlinear, its four output points $\{g(x),\, g(x+u),\, g(x+v),\, g(x+u+v)\}$ no longer close into a parallelogram in $V$: the actual fourth corner $g(x + u + v)$ is displaced away from the virtual affine corner $\tilde{y}_{11}$ by precisely $g$'s own second-order folding defect, $g(x + u + v) - \tilde{y}_{11} = \delta^2_{u, v} g(x)$.

Every standard shortcut of differential calculus breaks down when attempting to bridge that displacement across multilayer networks:
\begin{enumerate}[label=\textup{(\roman*)},leftmargin=2.2em,itemsep=3pt]
  \item \emph{Taylor expansion with quadratic remainder.} Expanding $f(g(x+u+v))$ around $f(\tilde{y}_{11})$ via $Df_{\tilde{y}_{11}}$ plus an $O(\|\delta^2_{u,v} g\|^2)$ remainder fails the moment the segment between $\tilde{y}_{11}$ and $g(x+u+v)$ crosses an activation kink, where $Df$ jumps discontinuously and no finite $C^{1,1}$ constant exists.
  \item \emph{Mean Value Theorem.} In hidden dimension $\dim W \ge 2$, a vector-valued map $f : V \to W$ admits no single intermediate point $\xi$ satisfying $f(b) - f(a) = Df_\xi(b - a)$ across all output coordinates simultaneously.
  \item \emph{Distributional derivatives.} Treating a kink's second derivative as zero almost everywhere discards kink-crossing curvature altogether, whereas treating it as a Dirac mass $\delta_0$ creates ill-defined products of distributions as soon as two layers compose.
\end{enumerate}
Inserting the virtual vertex $\tilde{y}_{11}$ as an algebraic pivot and bridging the single vector chord from $\tilde{y}_{11}$ to $g(x + u + v)$ with an exact linear secant map resolves all three obstructions at once, without assuming continuity or differentiability of either map.

\begin{definition}[Discrete Differences and Parallelogram Secant]
\label{def:discrete-fdb-secant}
Let $U, V, W$ be real vector spaces and let $g : U \to V$ and $f : V \to W$ be arbitrary maps. For any base point $x \in U$ and increments $u, v \in U$:
\begin{enumerate}[label=\textup{(\arabic*)},leftmargin=2em,itemsep=2pt]
  \item The \emph{first} and \emph{second forward finite differences} of $g$ are
  \begin{align}
  \delta_u g(x) &\;:=\; g(x + u) - g(x), \nonumber\\
  \delta^2_{u, v} g(x) &\;:=\; g(x + u + v) - g(x + u) - g(x + v) + g(x).
  \end{align}
  \item The \emph{virtual affine parallelogram vertex} of $g$ at $(x; u, v)$ is
  \begin{equation}
  \tilde{y}_{11} \;:=\; g(x) + \delta_u g(x) + \delta_v g(x) \;=\; g(x + u) + g(x + v) - g(x),
  \end{equation}
  so that $g(x + u + v) - \tilde{y}_{11} = \delta^2_{u, v} g(x)$ holds identically.
  \item An \emph{exact discrete secant operator} for $f$ across $a, b \in V$ is any linear map $S_f(a, b) : V \to W$ satisfying the chord identity $S_f(a, b)(b - a) = f(b) - f(a)$. Such a linear map always exists on real vector spaces: when $b \neq a$, extend $(b - a) \mapsto f(b) - f(a)$ linearly---for example via $\frac{\langle b-a, \cdot\rangle}{\|b-a\|_2^2}(f(b)-f(a))$ on $\mathbb{R}^m$, or via coordinatewise scalar chord slopes for elementwise maps---while at $b = a$ any linear map suffices.
\end{enumerate}
\end{definition}

On scalar activations $\sigma : \mathbb{R} \to \mathbb{R}$, $\delta_h\sigma = \Delta_h^{(1)}\sigma$ and $\delta^2_{h,h}\sigma = \Delta_h^{(2)}\sigma$ directly unify Part~I's forward differences with Part~IV's symmetric secant $\bar{S}_{\mathrm{sym},\sigma,h}(z) = \frac{1}{2}h^{-1}\bigl(\Delta_h^{(1)}\sigma(z) + \Delta_h^{(1)}\sigma(z - h)\bigr)$ and curvature jump $\Delta_h^{(2)}\sigma(z - h) = h\bigl(h^{-1}\Delta_h^{(1)}\sigma(z) - h^{-1}\Delta_h^{(1)}\sigma(z - h)\bigr)$ (Definition~\ref{def:intro-jet-mother}).

\begin{theorem}[Discrete Second-Order Composition Identity]
\label{thm:2-1}
Under Definition~\ref{def:discrete-fdb-secant}, let $g : U \to V$ and $f : V \to W$ be arbitrary maps without differentiability assumptions. Then for every $x, u, v \in U$ and any exact discrete secant operator $S_f(\tilde{y}_{11},\, g(x + u + v))$, the composite second difference factors with zero truncation error as
\begin{equation}
\label{eq:discrete-fdb}
\delta^2_{u, v}(f \circ g)(x)
\;=\;
\bigl(\delta^2_{\delta_u g(x),\, \delta_v g(x)} f\bigr)\bigl(g(x)\bigr)
\;+\;
S_f\bigl(\tilde{y}_{11},\, g(x + u + v)\bigr)\bigl(\delta^2_{u, v} g(x)\bigr).
\end{equation}
\end{theorem}

\begin{proof}[Proof sketch]
Add and subtract $f(\tilde{y}_{11})$ inside $\delta^2_{u,v}(f \circ g)(x)$. Because $g(x) + \delta_u g(x) = g(x+u)$ and $g(x) + \delta_v g(x) = g(x+v)$, the four evaluations at $\{g(x), g(x+u), g(x+v), \tilde{y}_{11}\}$ assemble verbatim into $(\delta^2_{\delta_u g(x),\,\delta_v g(x)} f)(g(x))$, while the remaining chord $f(g(x+u+v)) - f(\tilde{y}_{11})$ equals $S_f(\tilde{y}_{11}, g(x+u+v))(\delta^2_{u,v} g(x))$ by Definition~\ref{def:discrete-fdb-secant}(2)--(3) (Appendix~\ref{app:jet-algebra}).
\end{proof}

For $\dim V \ge 2$, the exact discrete secant map $S_f(a, b)$ of Definition~\ref{def:discrete-fdb-secant}\textup{(3)} is arbitrary on $(b - a)^\perp$ (and arbitrary on all of $V$ when $b = a$). Nevertheless, \eqref{eq:discrete-fdb} is completely value-invariant with respect to that choice because $S_f(\tilde{y}_{11}, g(x + u + v))$ acts solely on the chord $g(x + u + v) - \tilde{y}_{11} = \delta^2_{u,v} g(x)$.

Equation~\eqref{eq:discrete-fdb} cleanly separates the two physical roles of multilayer nonlinearity. The first term feeds the lower layer's first-order increments $(\delta_u g(x), \delta_v g(x))$ directly as the finite stencil of the upper layer's second-difference kernel $\delta^2 f$: it measures curvature newly generated inside $f$. The second term---the \emph{First-Order Secant Transport Term}---transports the lower layer's own non-affine folding defect $\delta^2_{u,v} g(x)$ linearly through the upper chord slope $S_f$. When $g$ is affine (such as a first-stage pre-activation map $x \mapsto A_1(\theta_1) x + b_1$), $\delta^2_{u,v} g \equiv 0$ kills the second term; when $f$ is an affine readout, $\delta^2 f \equiv 0$ kills the first; whenever two nonlinear layers compose, both channels act simultaneously. The same finite-scale departure from a classical derivation governs products: for any scalar maps $p, q : U \to \mathbb{R}$, $\Delta_u(pq)(x) = (\Delta_u p)(x)\,q(x) + p(x)\,(\Delta_u q)(x) + (\Delta_u p)(x)(\Delta_u q)(x)$ exhibits the quadratic Carry slot $(\Delta_u p)(\Delta_u q)$ as a non-derivation cup-product coboundary that vanishes under $h \to 0$ derivations.

\begin{remark}
Neither term in~\eqref{eq:discrete-fdb} can be dropped or replaced by an infinitesimal derivative without losing real network behavior. Dropping the first term erases upper-layer feature formation driven by affine pre-activations, while dropping the second blocks lower-layer nonlinear features from propagating upward. Likewise, replacing the chord secant $S_f(\tilde{y}_{11}, g(x+u+v))$ by a point derivative $Df_{g(x)}$ destroys exactness whenever $\tilde{y}_{11}$ and $g(x+u+v)$ straddle a kink; as Chapter~\ref{sec:contagion-infinity} proves, even a single infinitesimal Taylor link in a coupled proof chain collapses the certified step radius at kinks to zero.
\end{remark}

\begin{remark}
To see~\eqref{eq:discrete-fdb} operate across kinks with zero remainder, evaluate the canonical $\JMk{3}$ unit-kink ramp $\phi_+(z) = \max(z, 0)$ on $\mathbb{R}$ with $g(x) = \phi_+(x) - \frac{1}{2}$ and $f(y) = \phi_+(y)$ at $x = -1$, $u = v = 2$. Both $g$ and $f$ cross their kinks along this step: $g(-1) = -\frac{1}{2}$, $g(1) = \frac{1}{2}$, and $g(3) = \frac{5}{2}$, giving $\delta_u g(-1) = \delta_v g(-1) = 1$, virtual vertex $\tilde{y}_{11} = \frac{3}{2}$, and folding defect $\delta^2_{u,v} g(-1) = \frac{5}{2} - \frac{3}{2} = 1$. Directly, the composite second difference is $f(\frac{5}{2}) - 2f(\frac{1}{2}) + f(-\frac{1}{2}) = \frac{5}{2} - 1 + 0 = \frac{3}{2}$. On the right-hand side of~\eqref{eq:discrete-fdb}, the upper second difference across $\{-\frac{1}{2}, \frac{1}{2}, \frac{3}{2}\}$ contributes $f(\frac{3}{2}) - 2f(\frac{1}{2}) + f(-\frac{1}{2}) = \frac{1}{2}$, while the chord slope $S_f(\frac{3}{2}, \frac{5}{2}) = 1$ transports $\delta^2_{u,v} g(-1) = 1$, summing to $\frac{1}{2} + 1 = \frac{3}{2}$ exactly.
\end{remark}

%% file: chapters/ch02_second_jet_algebra/s02_order_multilayer_collapse.tex
\subsection{Order-\texorpdfstring{$2$}{2} Multilayer Collapse}
\label{sec:jet-depth-collapse}

Seeing a two-layer second difference split into two terms in~\eqref{eq:discrete-fdb}, one might expect an $L$-layer composition to branch recursively into $2^{L-1}$ cross-terms. At higher jet orders $n \ge 3$, combinatorial branching does occur: the $n$-th order chain-rule expansion sums over monotone chains $\hat{0} = \pi_0 \le \pi_1 \le \dots \le \pi_L = \hat{1}$ in the set-partition lattice $\mathcal{P}_n$, whose cardinality grows as the Bell numbers ($|\mathcal{P}_1| = 1$, $|\mathcal{P}_2| = 2$, $|\mathcal{P}_3| = 5$, $|\mathcal{P}_4| = 15, \dots$).

Order $n = 2$ occupies a unique combinatorial sweet spot. Because a two-element set $\{1, 2\}$ has only two partitions---the separated partition $\hat{0} = \{\{1\}, \{2\}\}$ and the fused partition $\hat{1} = \{\{1, 2\}\}$---any monotone chain from $\hat{0}$ to $\hat{1}$ across $L$ layers can make the jump $\hat{0} \to \hat{1}$ at \emph{at most one layer} $\ell \in \{1, \dots, L\}$. Geometrically, two input perturbations $(u, v)$ must propagate linearly as independent vectors through layers $1, \dots, \ell - 1$, fuse quadratically once through the second-jet operator $Q_\ell$ at layer $\ell$, and then ride linear first-jet transport as a single vector through layers $\ell + 1, \dots, L$. Two quadratic operators $Q_\ell$ and $Q_m$ ($m > \ell$) can never multiply each other at order $n = 2$, because $Q_\ell(P_{\ell-1,1} u, P_{\ell-1,1} v)$ already consumes both input tangents and outputs a single vector, leaving no second independent argument to feed $Q_m$. Deep second-jet composition therefore collapses without approximation into an exact $L$-term additive sum.

\begin{definition}[Composable $2$-Jets and Layerwise Propagators]
\label{def:two-jet-composition}
Let $U, V, W$ be real vector spaces.
\begin{enumerate}[label=\textup{(\arabic*)},leftmargin=2em,itemsep=2pt]
  \item A \emph{$2$-jet} from $U$ to $V$ is a pair $(J, Q)$ consisting of a linear first-jet map $J : U \to V$ and a bilinear second-jet map $Q : U \times U \to V$, with identity $2$-jet $\mathrm{id}_V^{(2)} := (\mathrm{id}_V, 0)$ on $V$. For composable $2$-jets $(J_1, Q_1) : U \to V$ and $(J_2, Q_2) : V \to W$, their \emph{second-jet composition} is
  \begin{equation}
  \label{eq:jet2-comp}
  (J_2, Q_2) \circ_2 (J_1, Q_1) \;:=\; \Bigl(J_2 \circ J_1,\; (u, v) \mapsto Q_2(J_1 u,\, J_1 v) + J_2\bigl(Q_1(u, v)\bigr)\Bigr).
  \end{equation}
  \item Given an $L$-step chain of composable $2$-jets $(J_\ell, Q_\ell) : V_{\ell-1} \to V_\ell$ ($\ell = 1, \dots, L$), define the \emph{linear segment propagator} $P_{b, a} : V_{a-1} \to V_b$ for $1 \le a \le b + 1 \le L + 1$ by $P_{b, a} := J_b \circ J_{b-1} \circ \dots \circ J_a$ when $a \le b$ and $P_{a-1, a} := \mathrm{id}_{V_{a-1}}$, and denote the composite $2$-jet by $(J_{L:1}, Q_{L:1}) := (J_L, Q_L) \circ_2 \dots \circ_2 (J_1, Q_1)$.
\end{enumerate}
\end{definition}

In Definition~\ref{def:two-jet-composition}, each formal $2$-jet $(J_\ell, Q_\ell)$ natively instantiates the finite-$h$ basis-extended forward differences $\bigl(J_h^{+,\mathcal{B}}(\theta_0),\, J_{h,2}^{\mathcal{B}}(\theta_0)\bigr)$ at any scale $h > 0$ (even at activation kinks), where for piecewise-linear $\JMk{3}$ layers any finite step pair $(u, v)$ that crosses a kink invokes Theorem~\ref{thm:2-1}'s exact stencil-dependent chord secant $S_f(\tilde{y}_{11}, g(x+u+v))$ and second difference $\delta^2 f$ without differentiability. The smooth multilinear jet $(Dg_x, D^2 g_x)$ appears strictly as the Principle~2 smooth slice (globally for smooth $\JMk{2}$ layers and on each open kink-free activation chamber of $\JMk{3}$ layers).

\begin{theorem}[Second-Jet Depth Collapse]
\label{thm:2-2}
Let $(J_\ell, Q_\ell) : V_{\ell-1} \to V_\ell$ ($\ell = 1, \dots, L$) be a chain of composable $2$-jets as in Definition~\ref{def:two-jet-composition}. Then:
\leavevmode
\begin{enumerate}[label=\textup{(\arabic*)},leftmargin=2em,itemsep=2pt]
  \item \emph{Monoid associativity and jet group $G^2$:} Second-jet composition $\circ_2$ is strictly associative with two-sided identity $(\mathrm{id}, 0)$. On a single space $V$, invertible first jets $J \in \mathrm{GL}(V)$ form the $2$-jet group $G^2(V)$ (non-abelian whenever $\dim V \ge 1$) with inverse $(J, Q)^{-1} = \bigl(J^{-1},\; (u, v) \mapsto -J^{-1} Q(J^{-1} u, J^{-1} v)\bigr)$.
  \item \emph{Exact $L$-channel additive collapse:} The composite $2$-jet satisfies $J_{L:1} = P_{L, 1}$ and
  \begin{equation}
  \label{eq:depth-L-collapse}
  Q_{L:1}(u, v) \;=\; \sum_{\ell=1}^{L} P_{L, \ell+1}\Bigl(Q_\ell\bigl(P_{\ell-1, 1} u,\; P_{\ell-1, 1} v\bigr)\Bigr).
  \end{equation}
  \item \emph{Upstream and downstream channel isolation:} If $u \in \ker P_{\ell-1, 1}$, every channel $m \ge \ell$ in~\eqref{eq:depth-L-collapse} vanishes identically (in particular, $u \in \ker P_{\ell, 1}$ kills every strictly higher channel $m > \ell$ leaving $P_{\ell-1,1} u$ unrestricted); if $\im Q_m \subseteq \ker P_{L, m+1}$ for all $m < \ell$, every lower channel $m < \ell$ vanishes. In particular, when $u \in \ker P_{\ell, 1}$ and $\im Q_m \subseteq \ker P_{L, m+1}$ for all $m < \ell$ (or when $Q_m = 0$ for all $m \neq \ell$), the composite second jet isolates layer $\ell$ cleanly as $Q_{L:1}(u, v) = P_{L, \ell+1}\bigl(Q_\ell(P_{\ell-1, 1} u, P_{\ell-1, 1} v)\bigr)$.
\end{enumerate}
\end{theorem}

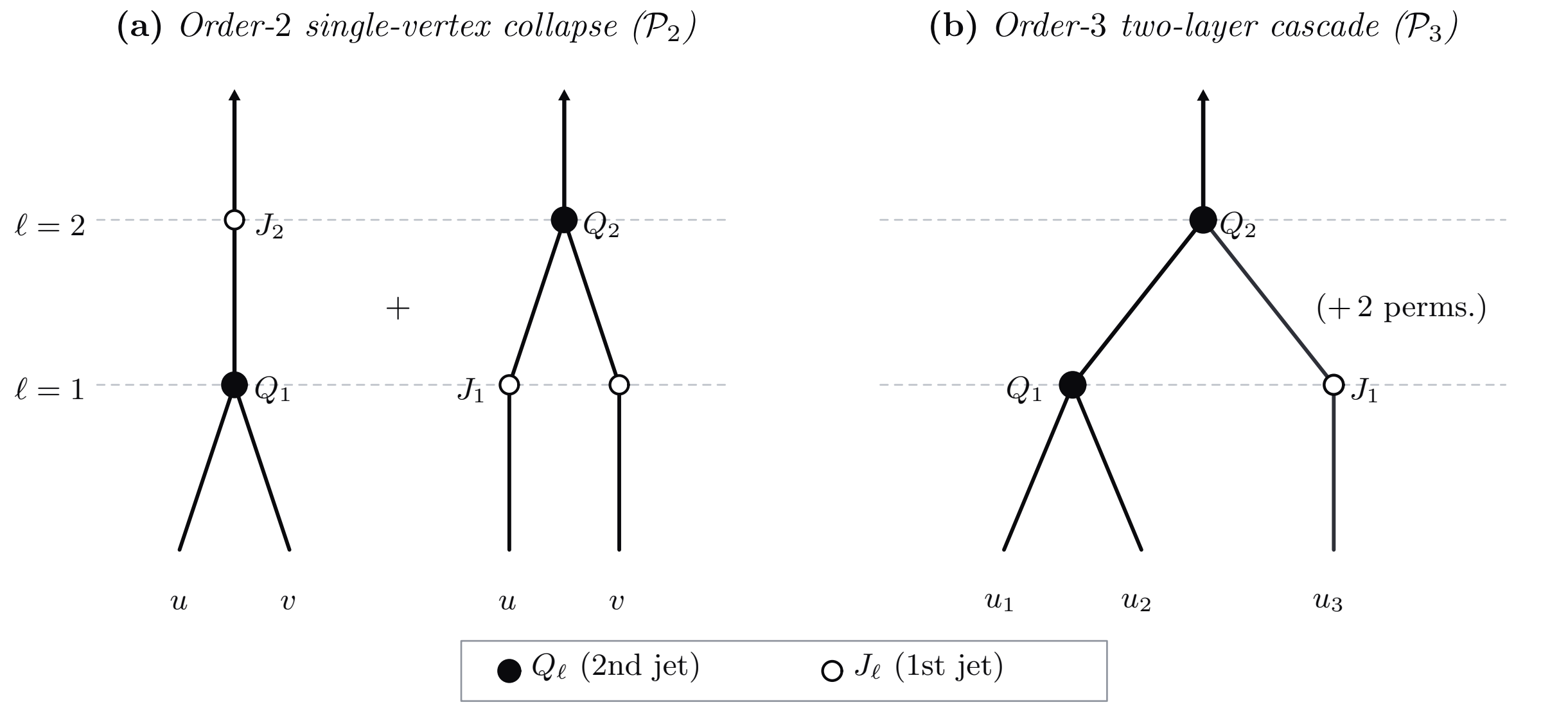
\begin{figure}[ht]
\centering
\resizebox{\textwidth}{!}{\input{figures/fig15_partition_fusion.tex}}
\caption{Set-partition composition diagrams across depth: \textbf{(a)}~at order $n = 2$ ($\mathcal{P}_2 = \{\hat{0}, \hat{1}\}$), two tangents $(u, v)$ fuse at one quadratic vertex $Q_\ell$ (solid dot) while other layers act linearly ($J_m$, open dots), yielding $L$ additive channels (Theorem~\ref{thm:2-2}); \textbf{(b)}~at order $n = 3$ ($\mathcal{P}_3$), two tangents fuse at $\ell_1 = 1$ ($Q_1$) and bind with $J_1 u_3$ at $\ell_2 = 2$ ($Q_2$), creating $3\binom{L}{2}$ cascades.}
\label{fig:partition-fusion}
\end{figure}

Theorem~\ref{thm:2-2} is purely algebraic and holds independently of layer widths or activation profiles. Comparing jet orders clarifies why the second jet is the natural harmonic arena of multilayer networks (Figure~\ref{fig:partition-fusion}): at $n = 1$, $|\mathcal{P}_1| = 1$ gives only the linear Jacobian product $P_{L,1}$, which vanishes along symmetry-breaking splits; at $n = 2$, $|\mathcal{P}_2| = 2$ unlocks layerwise feature creation while keeping all $L$ layers additively decoupled and individually addressable through $\ker P_{\ell,1}$; and at $n = 3$, $|\mathcal{P}_3| = 5$ introduces intermediate $2 + 1$ partitions that spawn $3\binom{L}{2}$ cross-layer quadratic cascades. Order $n = 2$ is therefore the unique linear bridge between trivial first-order propagation and higher-order circuit binding.

\begin{remark}
At depth $L = 3$, equation~\eqref{eq:depth-L-collapse} expands to the three-channel sum
\begin{equation}
Q_{3:1}(u, v) \;=\; J_3 J_2\bigl(Q_1(u, v)\bigr) \;+\; J_3\bigl(Q_2(J_1 u,\, J_1 v)\bigr) \;+\; Q_3\bigl(J_2 J_1 u,\, J_2 J_1 v\bigr),
\end{equation}
with zero cross-terms pairing two $Q_\ell$'s. Consequently, any Layer-$1$ twin-unit split $u \in \ker J_1$ extinguishes channels~$2$ and~$3$ automatically, transmitting Layer~$1$'s newly born quadratic feature $J_3 J_2(Q_1(u, v))$ to the output uncontaminated by upper-layer curvature (where serial map composition $\circ_2$ perturbs the base input in $V_0$ while holding upper-layer weights fixed, rather than simultaneous $(\theta_2, \dots, \theta_L)$ parameter motion).
\end{remark}

%% file: figures/fig15_partition_fusion.tex
\begingroup
\linespread{1.0}\selectfont\normalfont\normalsize
\setlength{\unitlength}{1pt}%
\setlength{\parindent}{0pt}%
\definecolor{ink}{rgb}{0.04,0.04,0.05}%
\definecolor{slate}{rgb}{0.18,0.19,0.22}%
\definecolor{muted}{rgb}{0.24,0.25,0.28}%
\providecommand{\partsc}[1]{}\renewcommand{\partsc}[1]{{\small\color{slate}P{\scriptsize\kern0.05em A\kern0.05em R\kern0.05em T}~#1}}%
\providecommand{\partch}[1]{}\renewcommand{\partch}[1]{{\scalebox{0.90}{\small\itshape\color{slate} #1}}}%
\providecommand{\partnm}[1]{}\renewcommand{\partnm}[1]{{\small\bfseries\color{ink} #1}}%
\providecommand{\ptitle}[2]{}\renewcommand{\ptitle}[2]{{\small\textbf{(#1)}\ \textit{#2}}}%
\providecommand{\flbl}[1]{}\renewcommand{\flbl}[1]{{\small #1}}%
\providecommand{\fbf}[1]{}\renewcommand{\fbf}[1]{{\small\bfseries #1}}%
\providecommand{\fit}[1]{}\renewcommand{\fit}[1]{{\scalebox{0.90}{\small\itshape\color{slate} #1}}}%
\providecommand{\axlbl}[1]{}\renewcommand{\axlbl}[1]{{\footnotesize\color{slate} #1}}%
\providecommand{\fsm}[1]{}\renewcommand{\fsm}[1]{{\footnotesize #1}}%
\providecommand{\fsmbf}[1]{}\renewcommand{\fsmbf}[1]{{\footnotesize\bfseries #1}}%
\vbox to 222.00bp{\hbox to 456.00bp{\color{ink}%
  \begin{picture}(456.00,222.00)(0,0)%
    \put(0,0){\includegraphics[width=456.00bp,height=222.00bp]{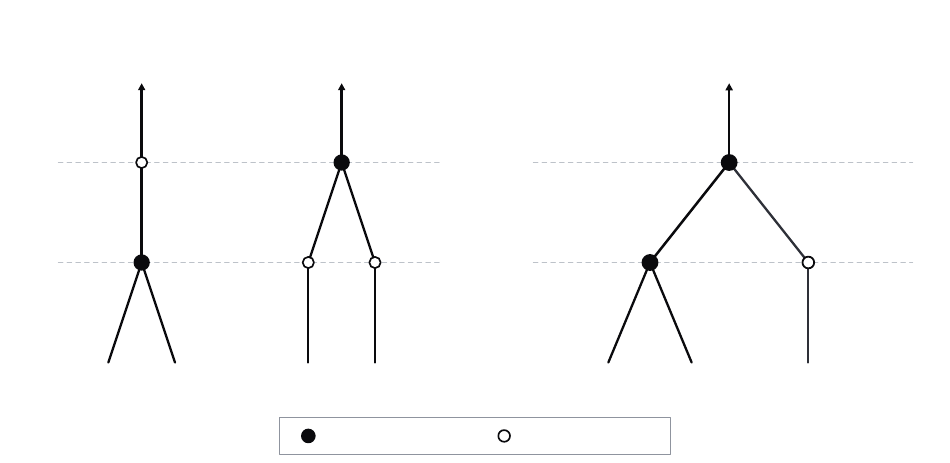}}%
    \put(11.00,198.00){\parbox{214.00bp}{\centering \ptitle{a}{Order-$2$ single-vertex collapse ($\mathcal{P}_2$)}}}
    \put(4.00,140.50){\parbox{36.00bp}{\raggedright \fsm{$\ell=2$}}}
    \put(4.00,92.50){\parbox{36.00bp}{\raggedright \fsm{$\ell=1$}}}
    \put(104.00,116.00){\parbox{24.00bp}{\centering \flbl{$+$}}}
    \put(74.00,92.00){\parbox{28.00bp}{\raggedright \fsmbf{$Q_1$}}}
    \put(74.00,140.00){\parbox{28.00bp}{\raggedright \fsm{$J_2$}}}
    \put(170.00,140.00){\parbox{28.00bp}{\raggedright \fsmbf{$Q_2$}}}
    \put(114.00,92.00){\parbox{28.00bp}{\raggedleft \fsm{$J_1$}}}
    \put(42.00,30.00){\parbox{20.00bp}{\centering \fsm{$u$}}}
    \put(74.00,30.00){\parbox{20.00bp}{\centering \fsm{$v$}}}
    \put(138.00,30.00){\parbox{20.00bp}{\centering \fsm{$u$}}}
    \put(170.00,30.00){\parbox{20.00bp}{\centering \fsm{$v$}}}
    \put(241.00,198.00){\parbox{214.00bp}{\centering \ptitle{b}{Order-$3$ two-layer cascade ($\mathcal{P}_3$)}}}
    \put(275.00,92.00){\parbox{30.00bp}{\raggedleft \fsmbf{$Q_1$}}}
    \put(394.00,92.00){\parbox{30.00bp}{\raggedright \fsm{$J_1$}}}
    \put(356.00,140.00){\parbox{32.00bp}{\raggedright \fsmbf{$Q_2$}}}
    \put(384.00,116.00){\parbox{68.00bp}{\raggedright \fsm{($+\,2$ perms.)}}}
    \put(280.00,30.00){\parbox{24.00bp}{\centering \fsm{$u_1$}}}
    \put(320.00,30.00){\parbox{24.00bp}{\centering \fsm{$u_2$}}}
    \put(376.00,30.00){\parbox{24.00bp}{\centering \fsm{$u_3$}}}
    \put(155.00,11.15){\parbox{76.00bp}{\raggedright \fsm{$Q_\ell$ (2nd jet)}}}
    \put(249.00,11.15){\parbox{72.00bp}{\raggedright \fsm{$J_\ell$ (1st jet)}}}%
  \end{picture}\hss}\vss}%
\endgroup

%% file: chapters/ch02_second_jet_algebra/s03_half_adder_group.tex
\subsection{The Step-\texorpdfstring{$2$}{2} Carry Cochain Group \texorpdfstring{$T^{(2)}(V)$}{T\textasciicircum(2)(V)}}
\label{sec:jet-half-adder}

In ordinary Euclidean vector calculus, parameter increments add commutatively in $\mathbb{R}^d$: opposite perturbations $(+\delta) + (-\delta) = 0$ cancel without leaving a trace, and applying two mini-batch updates $a$ then $b$ yields the exact same vector displacement $a + b$ as applying $b$ then $a$. In an actual redundant neural network trained at macroscopic step size $\eta > 0$, both cancellations are illusions of first-order truncation. When twin units split along opposite perturbations $(+\delta, -\delta)$, their first-order outputs cancel to zero while their quadratic variations add constructively as $(+\delta)(+\delta)^\top + (-\delta)(-\delta)^\top = 2\delta\delta^\top$. Conversely, when two distinct mini-batches step sequentially at finite $\eta > 0$, their first-order sum is order-invariant while reversing their order flips a signed second-order tensor $a b^\top - b a^\top$.

An intuitive picture for both effects is a binary \emph{half-adder}: in base~$2$, adding $1 + 1$ writes $0$ to the \emph{Sum} bit and emits $1$ into the \emph{Carry} bit. Algebraically, this structure is the \emph{step-$2$ Carry cochain group} $T^{(2)}(\mathbb{R}^d) = \mathbb{R}^d \times \mathbb{R}^{d \times d}$ equipped with the canonical second-order lift $\mathbf{j}_2(a) := (a, \tfrac{1}{2}a a^\top)$. Its bilinear overflow $a b^\top$ realizes the non-derivation cup-product coboundary in the Carry slot, separating sequential $\star$-multiplication of consecutive steps from parallel vector summation across a redundant twin-unit fiber~\textup{(\textbf{M1})} and splitting orthogonally as $\Sym \oplus \Skew$ into a symmetric dipole channel and an antisymmetric holonomy channel.

\begin{definition}[Step-$2$ Carry Cochain Group and Carry Projections]
\label{def:half-adder-group}
On $T^{(2)}(\mathbb{R}^d) := \mathbb{R}^d \times \mathbb{R}^{d \times d}$, define the \emph{Carry cochain multiplication} $\star$ by
\begin{equation}
\label{eq:half-adder-prod}
(a, A) \star (b, B) \;:=\; \bigl(a + b,\; A + B + a b^\top\bigr),
\end{equation}
where first-order increments add in the \emph{Sum slot} ($a + b \in \mathbb{R}^d$) and their bilinear outer product $a b^\top$ overflows into the \emph{Carry slot} ($\mathbb{R}^{d \times d}$). Equip $\mathbb{R}^{d \times d}$ with the Frobenius inner product $\langle M, N \rangle_F := \tr(M^\top N)$ and induced norm $\|M\|_F^2 := \langle M, M \rangle_F$, and decompose any Carry matrix $M \in \mathbb{R}^{d \times d}$ into its \emph{symmetric} and \emph{skew-symmetric} projections
\begin{equation}
\Sym(M) \;:=\; \tfrac{1}{2}(M + M^\top),
\qquad
\Skew(M) \;:=\; \tfrac{1}{2}(M - M^\top).
\end{equation}
\end{definition}

\begin{theorem}[Carry Cochain Group Law]
\label{thm:2-3}
Under Definition~\ref{def:half-adder-group}, $(T^{(2)}(\mathbb{R}^d), \star)$ satisfies:
\leavevmode
\begin{enumerate}[label=\textup{(\arabic*)},leftmargin=2em,itemsep=2pt]
  \item \emph{Non-abelian group structure:} $(T^{(2)}(\mathbb{R}^d), \star)$ is a non-abelian group (for $d \ge 2$) with two-sided identity $(0, 0)$ and explicit inverse $(a, A)^{-1} = (-a,\; -A + a a^\top)$.
  \item \emph{Group commutator as pure skew holonomy:} For the group commutator $[x, y]_\star := x \star y \star x^{-1} \star y^{-1}$, the Sum slot and preexisting Carry entries cancel identically, isolating pure antisymmetric holonomy:
  \begin{equation}
  \label{eq:half-adder-comm}
  \bigl[(a, A),\, (b, B)\bigr]_\star \;=\; \bigl(0,\; a b^\top - b a^\top\bigr) \;=\; \bigl(0,\; 2\,\Skew(a b^\top)\bigr).
  \end{equation}
  \item \emph{Dipole rectification ($\Sym$ Carry) versus sequential cancellation:} Let $\mathbf{j}_2(a) := (a, \tfrac{1}{2}a a^\top)$ be the canonical lift. Under sequential $\star$-multiplication on a single parameter vector, opposite pure steps yield $(+\delta, 0) \star (-\delta, 0) = (0, -\delta\delta^\top)$ and opposite canonical lifts invert each other as $\mathbf{j}_2(+\delta) \star \mathbf{j}_2(-\delta) = (0, 0)$. By contrast, componentwise vector-space summation $+$ on $\mathbb{R}^d \times \mathbb{R}^{d \times d}$ across a parallel twin-unit fiber~\textup{(\textbf{M1})} cancels in the Sum slot while rectifying quadratic self-carries constructively in $\{0\} \times \Sym$: $\mathbf{j}_2(+\delta) + \mathbf{j}_2(-\delta) = (0, +\delta\delta^\top)$ and $(+\delta)(+\delta)^\top + (-\delta)(-\delta)^\top = 2\delta\delta^\top = 2\,\Sym(\delta\delta^\top)$.
  \item \emph{Orthogonal Carry split:} For every $M \in \mathbb{R}^{d \times d}$, $M = \Sym(M) + \Skew(M)$ with $\langle \Sym(M),\, \Skew(M) \rangle_F = 0$, yielding for every step pair $a, b \in \mathbb{R}^d$ the Pythagorean Carry decomposition
  \begin{equation}
  \|a b^\top\|_F^2 \;=\; \|\Sym(a b^\top)\|_F^2 \;+\; \|\Skew(a b^\top)\|_F^2.
  \end{equation}
\end{enumerate}
\end{theorem}

\begin{figure}[ht]
\centering
\resizebox{0.80\textwidth}{!}{\input{figures/fig5_virtual_parallelogram.tex}}
\caption{Discrete second-jet algebra (Chapter~\ref{sec:jet-algebra}): \textbf{(a)}~virtual parallelogram vertex $\tilde{y}_{11} = g(x+u) + g(x+v) - g(x)$ (Definition~\ref{def:discrete-fdb-secant}, Theorem~\ref{thm:2-1}); \textbf{(b)}~step-$2$ Carry cochain group $T^{(2)}(V)$ (Definition~\ref{def:half-adder-group}, Theorem~\ref{thm:2-3}) flipping $\Skew(ab^\top) = \frac{1}{2}(ab^\top - ba^\top)$ under batch reversal while preserving $\Sym$.}
\label{fig:virtual-parallelogram}
\end{figure}
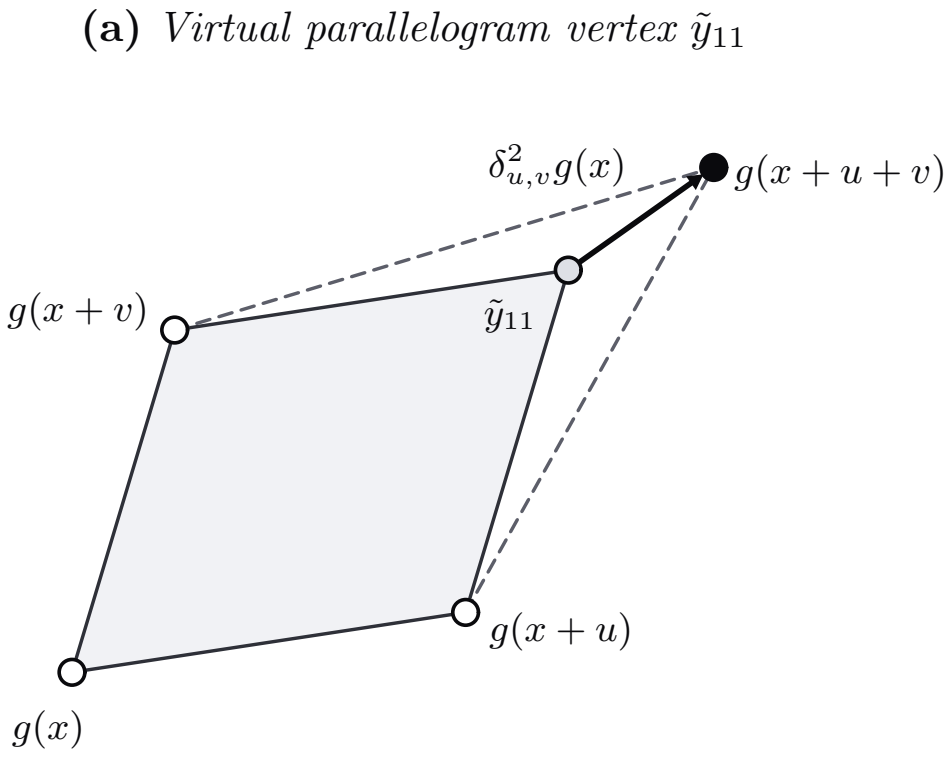

Theorem~\ref{thm:2-3} reveals why two seemingly unrelated phenomena of finite-step deep learning---unit symmetry breaking and mini-batch non-commutativity---belong to the same algebraic object yet never interfere with each other. Both live in the Carry slot of $T^{(2)}(\mathbb{R}^d)$, but they arise from distinct operations in Frobenius-orthogonal subspaces: parallel twin-unit summation~\textup{(\textbf{M1})} deposits symmetric dipole Carry $\mathbf{j}_2(+\delta) + \mathbf{j}_2(-\delta) \in \{0\} \times \Sym$ to excite the discrete second jets of jet-mother nonlinearities $\sigma \in \JM$ and carve localized features out of coarse ridges (Chapter~\ref{sec:ch2}), whereas sequential $\star$-multiplication on a single parameter vector generates skew-symmetric commutator Carry $\Skew$---mini-batch holonomy $[T_{B_1}, T_{B_2}]$ and epoch-order L\'evy area---to destabilize degenerate saddles and bias finite-step trajectories (Chapters~\ref{sec:hyperbolic-coupled-chapter} and~\ref{sec:contagion-infinity}). Passing to continuous-time gradient flow ($\eta \to 0$) sends $O(\eta^2)$ Carry to zero relative to $O(\eta)$ Sum drift, erasing both channels in a single stroke (Figure~\ref{fig:virtual-parallelogram}).

\begin{remark}
On $\mathbb{R}^2$, composing orthogonal unit steps $a = e_1 = (1, 0)^\top$ and $b = e_2 = (0, 1)^\top$ gives $(e_1, 0) \star (e_2, 0) = (e_1 + e_2,\, e_1 e_2^\top)$, whose Carry matrix splits equally into $\Sym(e_1 e_2^\top) = \frac{1}{2}(e_1 e_2^\top + e_2 e_1^\top)$ and $\Skew(e_1 e_2^\top) = \frac{1}{2}(e_1 e_2^\top - e_2 e_1^\top)$, each of squared Frobenius norm $\frac{1}{2}$. Reversing step order to $(e_2, 0) \star (e_1, 0)$ leaves the Sum slot and $\Sym(e_1 e_2^\top)$ unchanged while flipping the sign of $\Skew(e_1 e_2^\top)$, so the group commutator $[(e_1, 0), (e_2, 0)]_\star = (0,\, e_1 e_2^\top - e_2 e_1^\top)$ records twice the signed unit area enclosed by the two updates in the $(e_1, e_2)$ plane.
\end{remark}

%% file: figures/fig5_virtual_parallelogram.tex
\begingroup
\linespread{1.0}\selectfont\normalfont\normalsize
\setlength{\unitlength}{1pt}%
\setlength{\parindent}{0pt}%
\definecolor{ink}{rgb}{0.04,0.04,0.05}%
\definecolor{slate}{rgb}{0.18,0.19,0.22}%
\definecolor{muted}{rgb}{0.24,0.25,0.28}%
\providecommand{\partsc}[1]{}\renewcommand{\partsc}[1]{{\small\color{slate}P{\scriptsize\kern0.05em A\kern0.05em R\kern0.05em T}~#1}}%
\providecommand{\partch}[1]{}\renewcommand{\partch}[1]{{\scalebox{0.90}{\small\itshape\color{slate} #1}}}%
\providecommand{\partnm}[1]{}\renewcommand{\partnm}[1]{{\small\bfseries\color{ink} #1}}%
\providecommand{\ptitle}[2]{}\renewcommand{\ptitle}[2]{{\small\textbf{(#1)}\ \textit{#2}}}%
\providecommand{\flbl}[1]{}\renewcommand{\flbl}[1]{{\small #1}}%
\providecommand{\fbf}[1]{}\renewcommand{\fbf}[1]{{\small\bfseries #1}}%
\providecommand{\fit}[1]{}\renewcommand{\fit}[1]{{\scalebox{0.90}{\small\itshape\color{slate} #1}}}%
\providecommand{\axlbl}[1]{}\renewcommand{\axlbl}[1]{{\footnotesize\color{slate} #1}}%
\providecommand{\fsm}[1]{}\renewcommand{\fsm}[1]{{\footnotesize #1}}%
\providecommand{\fsmbf}[1]{}\renewcommand{\fsmbf}[1]{{\footnotesize\bfseries #1}}%
\vbox to 206.00bp{\hbox to 456.00bp{\color{ink}%
  \begin{picture}(456.00,206.00)(0,0)%
    \put(0,0){\includegraphics[width=456.00bp,height=206.00bp]{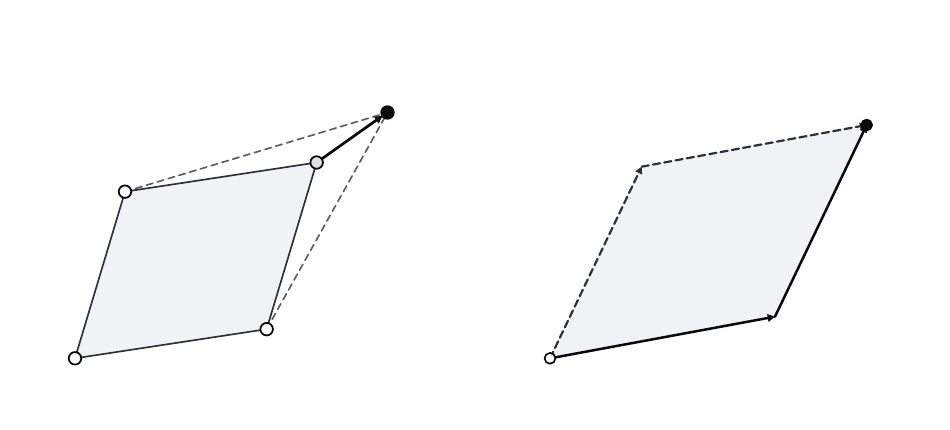}}%
    \put(9.00,182.00){\parbox{214.00bp}{\centering \ptitle{a}{Virtual parallelogram vertex $\tilde{y}_{11}$}}}
    \put(22.00,18.00){\parbox{56.00bp}{\raggedright \fsm{$g(x)$}}}
    \put(134.00,41.00){\parbox{62.00bp}{\raggedright \fsm{$g(x+u)$}}}
    \put(-4.00,116.00){\parbox{58.00bp}{\raggedleft \fsm{$g(x+v)$}}}
    \put(109.00,115.00){\parbox{36.00bp}{\raggedleft \fsm{$\tilde{y}_{11}$}}}
    \put(191.50,148.50){\parbox{68.00bp}{\raggedright \fsmbf{$g(x+u+v)$}}}
    \put(106.00,150.00){\parbox{60.00bp}{\raggedleft \fsmbf{$\delta^2_{u,v} g(x)$}}}
    \put(241.00,182.00){\parbox{214.00bp}{\centering \ptitle{b}{Signed L\'evy area in $T^{(2)}(V)$}}}
    \put(284.00,88.00){\parbox{112.00bp}{\centering \fsm{$\tfrac{1}{2}(a b^\top - b a^\top)$}}}
    \put(310.00,32.00){\parbox{68.00bp}{\raggedright \fsmbf{$a \to b$}}}
    \put(298.00,138.00){\parbox{68.00bp}{\raggedleft \fsm{$b \to a$}}}%
  \end{picture}\hss}\vss}%
\endgroup

%% file: chapters/ch02_second_jet_algebra/s04_porteous_tensor_stage_ratchet.tex
\subsection{Kernel-Fiber Second-Order Escape Tensor and Stage Ratchet}
\label{sec:jet-porteous-ratchet}

What happens when we apply the $2$-jet composition law (Definition~\ref{def:two-jet-composition}) to a neural training objective $L = \ell \circ \Phi$? Here $\Phi : \Theta \to \mathcal{F}$ maps parameters to network outputs and $\ell : \mathcal{F} \to \mathbb{R}$ evaluates the outer task loss. By~\eqref{eq:jet2-comp}, the second variation of $L$ splits into two pieces with opposite geometric characters: an outer metric pullback $H_A$ along active tangent directions $\im D\Phi$, and an inner pairing $H_B$ coupling the functional residual $D\ell$ against the architectural second jet $D^2\Phi$.

In classical Riemannian and regular information geometry, $H_B$ is treated as a coordinate nuisance and absorbed into an affine connection. Away from a critical point ($D_\theta L \neq 0$), a nonlinear reparameterization $\theta = \psi(\tilde{\theta})$ shifts $\tilde{H}_B$ by $D_\theta L(Q_\psi(\tilde{u}, \tilde{v}))$, so a curved chart bend $Q_\psi$ can alter the sign of raw $H_B$ at will. At a neural stage boundary, however, this objection reverses completely. Once descent exhausts all open tangent directions in $\im D\Phi$, the parameter gradient $D_\theta L = D\ell \circ D\Phi$ vanishes while the task error $D\ell$ remains nonzero along the unresolved cokernel $\coker D\Phi$. At that stationary plateau, $D_\theta L(Q_\psi)$ disappears identically without an inverse metric or connection, promoting $H_B$ on $\ker D\Phi$ to the coordinate-invariant kernel-fiber second-order escape tensor.

Keeping $H_A$ and $H_B$ together exposes the algebraic arrow of time in stage-wise feature learning. Along a twin-unit split $u \in \ker D\Phi$, $H_A$ is identically blind ($H_A(u, u) = 0$), so negative $H_B$ curvature alone drives symmetry breaking out of the singular stratum (\emph{Ascent}). Once the split opens a new functional direction in $\im D\Phi$ and absorbs that residual band, $H_B$ turns off while strict convexity of $\ell$ switches $H_A(u, u) > 0$ on, raising a positive-definite metric barrier against collapse (\emph{Lock}). Throughout this section we write $(D\Phi, D^2\Phi) := (J_\Phi, Q_\Phi)$ as formal $2$-jet operators in the composition groupoid $(J^2, \circ_2)$ (extending $G^2(V)$ from Theorem~\ref{thm:2-2}); fixed-$h$ frame-adapted stencil operators and their affine covariant pullback $\tilde{\mathcal{B}} = J_\psi^{-1}\mathcal{B}$ are developed in Definition~\ref{def:discrete-rank-birth} and Remark~\ref{rem:ch4-relu-open-cone}, while finite-step nonlinear composition across kinks carries Theorem~\ref{thm:2-1}'s chord-secant shift $S_\Phi$.

\begin{definition}[Composite Loss Split and Cokernel Form]
\label{def:partA-partB}
Let $\Theta$ and $\mathcal{F}$ be real vector spaces. Let $\Phi : \Theta \to \mathcal{F}$ carry formal $2$-jet $(D\Phi, D^2\Phi) := (J_\Phi, Q_\Phi)$ at $\theta \in \Theta$ (symmetric bilinear $Q_\Phi$), and let $\ell : \mathcal{F} \to \mathbb{R}$ carry formal $2$-jet $(D\ell, D^2\ell)$ at $\Phi(\theta)$ (symmetric bilinear $D^2\ell$), with composite first jet $D_\theta L := D\ell \circ D\Phi : \Theta \to \mathbb{R}$.
\begin{enumerate}[label=\textup{(\arabic*)},leftmargin=2em,itemsep=2pt]
  \item The second-jet bilinear form $H_L$ of $L = \ell \circ \Phi$ decomposes as
  \begin{equation}
  \label{eq:partA-partB}
  H_L(u, v) \;:=\; \underbrace{D^2\ell\bigl(D\Phi\,u,\; D\Phi\,v\bigr)}_{\text{Part~A}\; (H_A(u, v))}
  \;+\;
  \underbrace{D\ell\bigl(D^2\Phi(u, v)\bigr)}_{\text{Part~B}\; (H_B(u, v))}.
  \end{equation}
  \item The \emph{first-order singular kernel}, \emph{tangent image}, and \emph{unresolved cokernel} at $\theta$ are
  \begin{equation}
  K_1 \;:=\; \ker D\Phi \subseteq \Theta,
  \qquad
  I_1 \;:=\; \im D\Phi \subseteq \mathcal{F},
  \qquad
  C_1 \;:=\; \mathcal{F} / I_1,
  \end{equation}
  with quotient projection $\pi_{C_1} : \mathcal{F} \to C_1$ and \emph{kernel-fiber second-order escape tensor} $\mathrm{II}_{\mathrm{sing}} := \pi_{C_1} \circ D^2\Phi|_{K_1 \times K_1} : K_1 \times K_1 \to C_1$.
\end{enumerate}
\end{definition}

For Theorem~\ref{thm:2-4}, let $\psi : \tilde{\Theta} \to \Theta$ be a $2$-jet map $(J_\psi, Q_\psi)$ with symmetric bilinear $Q_\psi$, assuming $J_\psi : \tilde{\Theta} \xrightarrow{\sim} \Theta$ is a linear isomorphism when identifying $K_1$ across charts in parts~\textup{(3)}--\textup{(4)}. Write $(D\tilde{\Phi}, D^2\tilde{\Phi}) := (D\Phi, D^2\Phi) \circ_2 (J_\psi, Q_\psi)$ in $(J^2, \circ_2)$ with pulled-back forms $\tilde{H}_A$, $\tilde{H}_B$, and $\tilde{H}_L = \tilde{H}_A + \tilde{H}_B$; the same identities apply on smooth $C^2$ Principle~2 slices, while affine maps ($Q_\psi = 0$) carry exact covariant pullback at fixed $h > 0$ (Corollary~\ref{cor:2-4-finite-h-rank-jump} and Section~\ref{sec:coupling-eos}).

\begin{theorem}[Escape-Tensor Invariance and Stage Ratchet]
\label{thm:2-4}
Under Definition~\ref{def:partA-partB} and the $2$-jet reparameterization $\psi = (J_\psi, Q_\psi)$ above:
\leavevmode
\begin{enumerate}[label=\textup{(\arabic*)},leftmargin=2em,itemsep=2pt]
  \item \emph{Part~A covariance and singular blindness:} Independently of $Q_\psi$,
  \begin{equation}
  \tilde{H}_A(\tilde{u}, \tilde{v}) \;=\; H_A(J_\psi \tilde{u},\, J_\psi \tilde{v})
  \qquad (\forall\,\tilde{u}, \tilde{v} \in \tilde{\Theta}),
  \end{equation}
  and $H_A(u, v) = 0$ identically whenever $u \in K_1$ or $v \in K_1$.
  \item \emph{Exact Part~B reparameterization remainder:} For all $\tilde{u}, \tilde{v} \in \tilde{\Theta}$,
  \begin{equation}
  \label{eq:partB-transform}
  \tilde{H}_B(\tilde{u}, \tilde{v})
  \;=\; H_B(J_\psi \tilde{u},\, J_\psi \tilde{v}) \;+\; D_\theta L\bigl(Q_\psi(\tilde{u}, \tilde{v})\bigr).
  \end{equation}
  \item \emph{Escape-tensor invariance at stationarity:} Cokernel projection eliminates $Q_\psi$ identically,
  \begin{equation}
  \pi_{C_1}\bigl(D^2\tilde{\Phi}(\tilde{u}, \tilde{v})\bigr) \;=\; \pi_{C_1}\bigl(D^2\Phi(J_\psi \tilde{u},\, J_\psi \tilde{v})\bigr),
  \end{equation}
  so $\mathrm{II}_{\mathrm{sing}}$ is independent of $Q_\psi$. At $D_\theta L = 0$, the remainder in~\eqref{eq:partB-transform} vanishes and both $\tilde{H}_B$ and $\tilde{H}_L$ transform as $(0, 2)$-tensors.
  \item \emph{Stage-ratchet ascent ($k \to k+1$):} At $D_\theta L = 0$, every $u \in K_1$ satisfies $H_A(u, u) = 0$ and $H_L(u, u) = H_B(u, u) = D\ell(D^2\Phi(u, u))$. Whenever $H_B(u, u) < 0$, necessarily $\mathrm{II}_{\mathrm{sing}}(u, u) \neq 0$, giving a chart-invariant negative-curvature escape direction.
  \item \emph{Active-cone positive-definite metric lock:} Once $D\Phi\,u \neq 0$, strict outer convexity on $\im D\Phi$ gives $H_A(u, u) = D^2\ell(D\Phi\,u, D\Phi\,u) > 0$. Whenever $H_B(u, u) = 0$ (more sharply, $H_B(u, u) > -H_A(u, u)$), we obtain $H_L(u, u) > 0$, locking the opened stage against reversal.
\end{enumerate}
\end{theorem}

On finite-dimensional parameter spaces, pairing Part~B ascent with Section~\ref{sec:coupling}'s finite-stencil Schur complement upgrades algebraic escape-tensor non-vanishing to a quantitative rank jump at any fixed stencil scale $h > 0$, without any $C^{2,1}$ regularity hypothesis.

\begin{corollary}[Quantitative Finite-$h$ Stage-Ratchet Rank Jump]
\label{cor:2-4-finite-h-rank-jump}
Let $\theta_0, u \in E = \Theta$ be finite-dimensional with $B_0 = D^2\ell \succ 0$, fix $h > 0$ and $t \neq 0$, and let $J_h$ be the centered finite-stencil Jacobian of Definition~\ref{def:discrete-rank-birth}\textup{(2)} (or forward $J_h^{+,\mathcal{B}}$ per Remark~\ref{rem:ch4-relu-open-cone}) with respect to a fixed basis $\mathcal{B}$. Assume the hypotheses of Theorem~\ref{thm:3-1c-discrete-multidim-birth}\textup{(2)} (from Section~\ref{sec:coupling}): a direct-sum split $E = W_0 \oplus K_1^{(h)}$ around the discrete kernel $K_1^{(h)} := \ker J_h(\theta_0)$ ($\varepsilon_0 = 0$) with $J_h(\theta_0)|_{W_0}$ coercive, a subspace $V_2 \subseteq K_1^{(h)}$ of dimension $r_2 \ge 1$, uniform outer curvature bounds $\lambda_B B_0 \preceq B(\theta_0 + tu) \preceq \Lambda_B B_0$ ($0 < \lambda_B \le \Lambda_B < \infty$), and non-negative cross-coupling constants $\alpha_\parallel, \alpha_\perp, \beta_V \ge 0$ with birth margin $\kappa_{\mathrm{birth}} > 0$ obeying~\eqref{eq:discrete-birth-margin}. Writing $g_{A,h}$ for the finite-stencil Gauss--Newton pullback from Section~\ref{sec:coupling}, we have
\begin{equation*}
  \operatorname{rank} g_{A,h}(\theta_0 + tu) \;\ge\; \operatorname{rank} g_{A,h}(\theta_0) \;+\; r_2.
\end{equation*}
\end{corollary}

No $C^{2,1}$ hypothesis enters Corollary~\ref{cor:2-4-finite-h-rank-jump}, and the rank jump is preserved at fixed $h > 0$ under affine covariant frame pullback $\tilde{\mathcal{B}} = J_\psi^{-1}\mathcal{B}$ (Section~\ref{sec:coupling-eos}); the corresponding smooth $C^{2,1}$ pullback recovery appears as the Principle~2 remark in Appendix~\ref{app:jet-algebra} and Corollary~\ref{cor:3-1e-smooth-slice-recovery}. On such a Principle~2 smooth slice, Theorem~\ref{thm:2-4}\textup{(4)} supplies the seed dimension directly: $H_B(u, u) < 0$ at $D_\theta L = 0$ forces $\mathrm{II}_{\mathrm{sing}}(u, u) \neq 0$, ensuring $r_2 = r_2(u) \ge 1$.

\begin{remark}
In a linear model $\Phi(\theta) = X\theta$, the architectural second jet vanishes identically ($D^2\Phi \equiv 0$), killing Part~B everywhere. Linear predictors live entirely inside Part~A and can never execute a stage jump. Non-affine jet-mother functions $\sigma \in \JM$ (whose discrete second-jet kernels are constructed in Chapter~\ref{sec:ch2}) are therefore indispensable for Part~B feature birth.
\end{remark}

Theorem~\ref{thm:2-4} draws a sharp methodological boundary between two common errors in second-order optimization. Trusting the raw Euclidean Hessian $H_L$ away from stationarity ($D_\theta L \neq 0$) confuses genuine feature curvature with arbitrary parameter-scaling distortion $D_\theta L(Q_\psi)$. Conversely, discarding $H_B$ altogether---as Gauss--Newton and regular natural-gradient methods do---makes the optimizer blind to every symmetry-breaking escape direction on $K_1$. Only retaining the coupled $(H_A, H_B)$ pair captures both unstable Part~B feature birth and subsequent Part~A metric lock.

This decomposition also explains why the monograph avoids metric inversion altogether. Under an exponential-family loss such as cross-entropy with natural parameter $\zeta = \Phi_\theta(x)$, outer Fisher covariance $\mathcal{I}(\zeta)$, and mean parameter $\mu(\zeta)$, Part~A is the pullback Fisher matrix $G_F(\theta) = (D\Phi_\theta)^\top \mathcal{I}(\zeta)\,D\Phi_\theta$ while Part~B pairs $\mu(\zeta) - \mu^*$ against $D^2\Phi$. Inside the open tangent image $I_1 = \im D\Phi_\theta$, inverting $G_F$ accelerates in-stage descent. On a singular symmetry stratum $K_1 = \ker D\Phi_\theta \neq \{0\}$, however, $G_F$ vanishes on $K_1$ and $D_\theta L = (D\Phi_\theta)^\top(\mu(\zeta) - \mu^*)$ drops to zero, stalling the natural-gradient step $-G_F(\theta)^{-1} D_\theta L$. Even isotropic Tikhonov damping $(G_F + \lambda I)^{-1}$ neither injects Part~B curvature into a first-order update nor separates active splits in $K_1 \setminus K_2$ from inert gauge orbits in $K_2^{\mathrm{str}}$. Working directly with covariant jet forms keeps every identity globally well-defined across rank-drop strata.

\paragraph{Bibliographical notes.}
The higher-order chain rule originates with Fa\`a di Bruno \cite{faa-di-bruno1855}, set-partition form on $\mathcal{P}_n$ with Hardy \cite{hardy2006combinatorics}, intrinsic jets $J^k(E, F)$ with Ehresmann \cite{ehresmann1951} (see Saunders \cite{saunders1989geometry}), and algorithmic differentiation \cite{griewank2008evaluating}. Theorems~\ref{thm:2-1}--\ref{thm:2-2} recast $n = 2$ without differentiability via exact chord secants. Definition~\ref{def:half-adder-group} and Theorem~\ref{thm:2-3} give the finite-step counterpart of Chen's signature \cite{chen1977iterated} and Lyons's rough paths \cite{lyons1998rough}. Intrinsic singular derivatives \cite{porteous1971} link $\mathrm{II}_{\mathrm{sing}}$ (Theorem~\ref{thm:2-4}) to permutation strata \cite{simsek2021geometry,arXiv:2105.14573}. In particular, our negative escape-tensor curvature criterion $H_B(u, u) < 0$ on $K_1$ parallels the second-order splitting condition of Liu, Wu, and Wang's \emph{Splitting Steepest Descent} \cite{arXiv:1910.02366}, formulated here as a chart-invariant cokernel criterion on fixed-width redundant stages. Classical Fisher natural gradient and dual statistical geometry trace to Rao \cite{rao1945information}, Efron \cite{efron1975defining}, Amari \cite{amari1985differential,doi:10.1162/089976698300017746}, and singular neuromanifold plateaus \cite{fukumizu-amari-2000,amari-park-ozeki-2006}; Chapter~\ref{sec:singular-filtration} refines $K_1 = \ker D\Phi$ into a higher-jet filtration.

%% file: chapters/ch03_singular_filtration/index.tex
\section{Metric Birth}
\label{sec:singular-filtration}

Chapter~\ref{sec:jet-algebra} decomposed the second variation of a composite loss $L = \ell \circ \Phi$ into Part~A and Part~B, showing that at any in-stage stationary plateau $D_\theta L = 0$, Part~B promotes on the first-order singular fiber $K_1 = \ker D\Phi_0$ to the intrinsic cokernel second fundamental form $\mathrm{II}_{\mathrm{sing}}$ (Definition~\ref{def:partA-partB} and Theorem~\ref{thm:2-4}). On a redundant network~\textup{(\textbf{M1})}, however, $K_1$ mixes two opposite phenomena: active symmetry-breaking splits $(+\delta, -\delta)$ whose second jet exits $I_1 = \im D\Phi_0$ to open new functional dimensions, and inert gauge symmetries such as positively homogeneous Dinh rescalings $(a, w) \mapsto (e^s a, e^{-s} w)$ or dormant zero-output perturbations. Section~\ref{sec:filtration-invariance} separates the two by refining $K_1$ into the singular jet filtration $E \supseteq K_1 \supseteq K_2 \supseteq K_2^{\mathrm{str}}$ via $\mathcal{B}$-adapted finite-difference jets at fixed $h > 0$, confining continuous gauge orbits inside $K_2^{\mathrm{str}}$. Section~\ref{sec:coupling-eos} then tracks parameters once they step off $K_1$, isolating the exact finite-step product law for active curvature drift near the $2/\eta$ stability ceiling and proving smoothness-free multidimensional Schur rank birth, whose active-block Schur complement $S_{VV}(t) = G_{VV}(t) - G_{VW}(t) G_{WW}(t)^{-1} G_{WV}(t)$ rises polynomially as $t^2$ without the $t^{-2}$ blow-up of a global pseudoinverse $G_h(t)^+$.

\input{chapters/ch03_singular_filtration/s01_intrinsic_jet_filtration}
\input{chapters/ch04_third_jet_cascades/index}

%% file: chapters/ch03_singular_filtration/s01_intrinsic_jet_filtration.tex
\subsection{Intrinsic Jet Filtration}
\label{sec:filtration-invariance}

Why do we need \emph{two} distinct second-order sub-kernels inside $K_1$, and why must their defining condition test membership in the tangent image $I_1 = \im D\Phi_0$ rather than strict vanishing $= 0$? Both requirements are forced by concrete neural examples.

\paragraph{Self-splitting versus assisted waking ($K_2$ vs.\ $K_2^{\mathrm{str}}$).}
Consider a dormant hidden unit whose outgoing readout weight vanishes ($a_j = 0$). Perturbing its incoming weight alone ($v = (0, \delta w_j) \in K_1$) leaves the network output identically zero to all orders, so $D^2\Phi_0(u, v) \in I_1$ for every singular perturbation $u \in K_1$. Pairing $v$ with a regular perturbation $w = (\delta a_j, 0) \notin K_1$ nevertheless wakes the unit immediately at second order ($D^2\Phi_0(w, v) \notin I_1$). Separating self-activatable splits from regular-assisted directions and inert gauge fibers therefore requires testing $D^2\Phi_0(\cdot, v) \in I_1$ both against $K_1$ alone (defining $K_2$) and against the full space $E$ (defining $K_2^{\mathrm{str}}$).

\paragraph{Cokernel projection ($\in I_1$) versus raw vanishing ($= 0$).}
Along a continuous gauge orbit such as Dinh rescaling $(a, w) \mapsto (e^s a, e^{-s} w)$, the raw second derivative $D^2\Phi_0(w, v_0)$ is \emph{nonzero} in the ambient output space $F$: it tilts sideways inside the open tangent plane $I_1$. Only after projecting modulo $I_1$ into the unresolved cokernel $C_1 = F / I_1$ does a genuine gauge direction vanish invariantly across coordinate charts.

Write $E = \Theta$ and $F = \mathcal{F}$ for the finite-dimensional real parameter and output spaces, and let $\Phi : E \to F$ carry formal $3$-jet $(D\Phi_0, D^2\Phi_0, D^3\Phi_0) := (J_0, Q_0, C_0)$ at $\theta_0 \in E$ with symmetric bilinear $Q_0$ and symmetric trilinear $C_0$. At finite scale $h > 0$ these slots are instantiated directly by the $\mathcal{B}$-adapted finite-difference jets $(J_h^{+,\mathcal{B}}, J_{h,2}^{\mathcal{B}}, J_{h,3}^{\mathcal{B}})$ (distinct from the scalar stencil $\Delta_h^{(k)}\sigma$ of~\eqref{eq:canonical-jm-stencil}), restricting to classical derivatives on smooth Principle~2 slices. Retain $K_1 = \ker D\Phi_0$, $I_1 = \im D\Phi_0$, $C_1 = F / I_1$, $\pi_{C_1} : F \to C_1$, and $\mathrm{II}_{\mathrm{sing}}$ from Definition~\ref{def:partA-partB}, and choose a regular linear complement $E = W_0 \oplus K_1$ so that $D\Phi_0|_{W_0} : W_0 \xrightarrow{\sim} I_1$ is an isomorphism.

\begin{definition}[Singular Jet Filtration and Higher Kernel Fibers]
\label{def:singular-jet-filtration}
At finite scale $h > 0$ on a basis $\mathcal{B} = (b_1, \dots, b_p)$ of $E$, pair $J_h^{+,\mathcal{B}}$ and $J_{h,2}^{\mathcal{B}}$ of Definition~\ref{def:discrete-rank-birth}\textup{(3)} with the symmetric trilinear extension $J_{h,3}^{\mathcal{B}}\Phi(\theta_0)$ (shorthand $J_{h,3}^{\mathcal{B}}(\theta_0)$) defined by
\begin{equation*}
  J_{h,3}^{\mathcal{B}}\Phi(\theta_0)(b_i, b_j, b_k) \;:=\; h^{-3}\delta^3_{h b_i, h b_j, h b_k}\Phi(\theta_0),
  \qquad
  \delta^3_{u,v,w}\Phi(\theta_0) \;:=\; \delta_u\bigl(\delta^2_{v,w}\Phi\bigr)(\theta_0).
\end{equation*}
For any formal $3$-jet $(D\Phi_0, D^2\Phi_0, D^3\Phi_0)$ at $\theta_0$:
\begin{enumerate}[label=\textup{(\arabic*)},leftmargin=2em,itemsep=2pt]
  \item For each $u \in E$, the \emph{directional cokernel map} is $\mathrm{II}_u := \pi_{C_1} \circ D^2\Phi_0(u, \cdot)|_{K_1} : K_1 \to C_1$, with \emph{quadratic birth rank} $r_2(u) := \operatorname{rank}(\mathrm{II}_u)$.
  \item The \emph{second-jet kernel} $K_2$ and \emph{strong second-jet kernel} $K_2^{\mathrm{str}}$ at $\theta_0$ are
  \begin{align}
    K_2 &\;:=\; \bigl\{v \in K_1 \;\big|\; \forall u \in K_1,\; D^2\Phi_0(u, v) \in I_1\bigr\}, \nonumber \\
    K_2^{\mathrm{str}} &\;:=\; \bigl\{v \in K_1 \;\big|\; \forall w \in E,\; D^2\Phi_0(w, v) \in I_1\bigr\}.
    \label{eq:porteous-kernels-tb}
  \end{align}
  \item The \emph{third-order singular fundamental form} on $K_2^{\mathrm{str}}$ is $\mathrm{III}_{\mathrm{sing}} := \pi_{C_1} \circ D^3\Phi_0|_{(K_2^{\mathrm{str}})^3} : (K_2^{\mathrm{str}})^3 \to C_1$.
\end{enumerate}
\end{definition}

Evaluating $x \mapsto \Phi(\theta)(x)$ on $N \ge 3$ sample inputs with $0 < |x_1| < |x_2| < |x_3|$ and $|wx_k| = kh$ ($k \in \{1, 2, 3\}$, $h > 0$) on the biasless $b = 0$ slice (and $N \ge 4$ sample inputs including $x_k = (kh - b)/w$, $k \in \{0, 1, 2, 3\}$, $h > 0$, for the general biased $b \neq 0$ finite-difference witness immediately below; so $\dim F = N < \infty$, avoiding antipodal odd-function collapse under $\tanh$), a single hidden fiber realizes all three tiers of the filtration on its Principle~2 smooth slice.

\paragraph{Active twin-unit split ($K_1 \setminus K_2$).}
For biased twin units $a_1\sigma(w_1 x + b_1) + a_2\sigma(w_2 x + b_2)$ at $a_1 = a_2 = a \neq 0$, $w_1 = w_2 = w \neq 0$, and $b_1 = b_2 = b \neq 0$ with smooth $\sigma \in \JMk{2}$, we have $I_1 = \mathrm{span}\{\sigma(z),\, x\sigma'(z),\, \sigma'(z)\} = \mathrm{span}\{\sigma(z),\, z\sigma'(z),\, \sigma'(z)\}$ ($z := wx + b$). The antisymmetric bias split $u_b = (0, 0, 0, 0, +\delta, -\delta)$ ($\delta \neq 0$) obeys $D\Phi_0 u_b = 0$ and $D^2\Phi_0(u_b, u_b) = 2 a \delta^2 \sigma''(z)$. For $\tanh$ on any $N \ge 4$ sample inputs including $x_k = (kh - b)/w$ ($k \in \{0, 1, 2, 3\}$, $h > 0$), $\tanh''(z) = -2\tanh(z)\,\mathrm{sech}^2(z) \notin I_1$: otherwise, evaluating at $z_k = wx_k + b = kh$ and multiplying by $\cosh^2 z > 0$ gives $\frac{c_0}{2}\sinh(2z) + c_1 + c_2 z = -2\tanh z$ on $\{0, h, 2h, 3h\}$. Applying $\Delta_h^{(2)}$ at $z = 0, h$ annihilates $c_1 + c_2 z$ and forces $\frac{\Delta_h^{(2)}[\sinh(2\cdot)](h)}{\Delta_h^{(2)}[\sinh(2\cdot)](0)} = \frac{\Delta_h^{(2)}\tanh(h)}{\Delta_h^{(2)}\tanh(0)}$ (note $\Delta_h^{(2)}[\sinh(2\cdot)](0) = \sinh(4h) - 2\sinh(2h) = 2\sinh(2h)(\cosh(2h) - 1) > 0$ and $\Delta_h^{(2)}\tanh(0) = -\kappa_2 < 0$, so $c_0 \neq 0$ and both denominators are nonzero). Yet exact hyperbolic identities give $\frac{\Delta_h^{(2)}[\sinh(2\cdot)](h)}{\Delta_h^{(2)}[\sinh(2\cdot)](0)} = 2\cosh(2h) > 2 > \frac{2}{1 + \tanh^2 h}\frac{\cosh(2h)}{\cosh h\,\cosh(3h)} = \frac{\Delta_h^{(2)}\tanh(h)}{\Delta_h^{(2)}\tanh(0)}$ (since $\cosh h\,\cosh(3h) = \frac{1}{2}(\cosh(4h) + \cosh(2h)) > \cosh(2h)$ and $1 + \tanh^2 h > 1$), a contradiction. Thus $\mathrm{II}_{\mathrm{sing}}(u_b, u_b) \neq 0$. On the biasless $b \equiv 0$ slice, $N \ge 3$ inputs with $0 < |x_1| < |x_2| < |x_3|$ and $|wx_k| = kh$ ($k \in \{1, 2, 3\}$, $h > 0$, e.g.\ $x_k = kh/w$) already yield $D^2\Phi_0(u_w, u_w) = 2a\delta^2 x^2\tanh''(wx) \notin \mathrm{span}\{\tanh(wx), x\,\mathrm{sech}^2(wx)\}$. Indeed, writing $z := |wx| > 0$ and $s_x := \mathrm{sgn}(wx)$, oddness of $\tanh, \tanh''$ and evenness of $\mathrm{sech}^2$ factor $s_x$ out of all three basis functions on each row while $\mathrm{sgn}(w)$ (along with $|w|^{-1}, w^{-2}$) absorbs into the coefficients (in particular $\mathrm{sgn}(w)$ into the coefficient of $x\,\mathrm{sech}^2(wx)$); multiplying by $\cosh^2 z > 0$ and absorbing $-2$ into the constants yields $\frac{c_0}{2}\sinh(2z) + c_1 z = z^2\tanh z$ on $\{h, 2h, 3h\}$. Eliminating $c_1$ between $(h, 2h)$ and $(h, 3h)$ (note $\sinh(4h) - 2\sinh(2h) = 2\sinh(2h)(\cosh(2h) - 1) > 0$ and $4\tanh(2h) - 2\tanh h = \frac{2t(3 - t^2)}{1 + t^2} > 0$ for $t := \tanh h \in (0, 1)$, so $c_0 \neq 0$ and $h^2$ cancels) forces $\frac{\sinh(6h) - 3\sinh(2h)}{\sinh(4h) - 2\sinh(2h)} = \frac{9\tanh(3h) - 3\tanh h}{4\tanh(2h) - 2\tanh h}$, contradicting $2(\cosh(2h) + 1) > 4 > \frac{12(1 + t^2)}{3 + 8t^2 - 3t^4}$ (since $3 + 8t^2 - 3t^4 = (3 - t^2)(1 + 3t^2) > 0$ and $4(3 + 8t^2 - 3t^4) - 12(1 + t^2) = 4t^2(5 - 3t^2) > 0$); by contrast, non-$\JMk{2}$ $\sigma(z) = \sqrt{z}$ on $[1, 4]$ at $w = 1, b = 0$ has $x^2\sigma''(x) = -\frac{1}{4}\sigma(x) \in I_1$.

\paragraph{Dormant zero-readout unit ($K_2 \setminus K_2^{\mathrm{str}}$).}
For $a\,\sigma(wx)$ at $a = 0$ and $w \neq 0$ with non-homogeneous smooth $\sigma \in \JMk{2}$ such as $\tanh$ (on $x_k = kh/w$, $k \in \{1, 2\}$, $h > 0$: $z\,\mathrm{sech}^2 z = c\tanh z$, absorbing $w$ into $c$, multiplies by $\cosh^2 z$ to $z = \frac{c}{2}\sinh(2z)$ with $c \neq 0$, forcing $\sinh(2h) = \frac{1}{2}\sinh(4h) = \sinh(2h)\cosh(2h)$, contradicting $\cosh(2h) > 1$), we have $\sigma(wx) \not\equiv 0$ and $x\sigma'(wx) \notin \mathrm{span}\{\sigma(wx)\} = I_1$. Perturbing $v = (0, \delta w)$ ($\delta w \neq 0$) gives $D\Phi_0 v = 0$ and $D^2\Phi_0(v, v) = 0$, placing $v \in K_2$. Pairing $v$ with $u_{\mathrm{reg}} = (\delta a, 0) \in W_0$ ($\delta a \neq 0$) yields $D^2\Phi_0(u_{\mathrm{reg}}, v) = \delta a\,\delta w\,x\sigma'(wx) \notin I_1$, so $v \notin K_2^{\mathrm{str}}$.

\paragraph{Dinh rescaling orbit ($K_2^{\mathrm{str}}$).}
On an active positively $1$-homogeneous $\JMk{3}$ cone ($wx > 0$), $(a, w) \mapsto (e^s a, e^{-s} w)$ preserves $\Phi(a, w) = a w x$ identically. Its generator $v_0 = (a, -w)$ obeys $D\Phi_0 v_0 = 0$ and $D^2\Phi_0((\delta a, \delta w), v_0) = (\delta w\,a - \delta a\,w)x = -D\Phi_0(\delta a, -\delta w) \in I_1$ for every $(\delta a, \delta w) \in E$, placing $v_0 \in K_2^{\mathrm{str}}$.

\begin{remark}[Finite-scale twin-unit hat splits]
\label{rem:filtration-three-strata}
At finite scale $h > 0$, twin-unit splits fire directly via $\Delta_h^{(2)}\sigma$ of~\eqref{eq:canonical-jm-stencil} on both smooth $\JMk{2}$ profiles and kinked $\JMk{3}$ ramps ($\phi_+$) in $\mathcal{B} = (e_{a_1}, e_{a_2}, e_{w_1}, e_{w_2}, e_{b_1}, e_{b_2})$. A bias split $u_b = (0, 0, 0, 0, +\delta, -\delta)$ gives
\[
  J_{h,2}^{\mathcal{B}}(\theta_0)(u_b, u_b)(x)
  \;=\; 2 a \delta^2 h^{-2}\Delta_h^{(2)}\sigma(wx + b).
\]
For $\phi_+ \in \JMk{3}$, this is a compactly supported hat (positive for $a > 0$, peak $2a\delta^2/h$ at $wx + b = -h$) supported on $wx \in [-b - 2h, -b]$ (i.e.\ $[-b - 2h, -b]/w$ for $w > 0$, and $[-b, -b - 2h]/w$ for $w < 0$). For $x \neq 0$, a weight split $u_w = (0, 0, +\delta, -\delta, 0, 0)$ at $b \neq 0$ gives
\[
  J_{h,2}^{\mathcal{B}}(\theta_0)(u_w, u_w)(x)
  \;=\; 2 a \delta^2 h^{-2}\Delta_{|hx|}^{(2)}\sigma\bigl(wx + b - 2\max(0, -hx)\bigr),
\]
producing a localized wave on $\JMk{2}$ transition bands and, for $\phi_+ \in \JMk{3}$ whenever $w(w + 2h) > 0$, a compactly supported hat between $-b/w$ and $-b/(w + 2h)$ anchored at $x = -b/w$ with zero differentiability required. By contrast, a biasless $b = 0$ weight split with $w(w + 2h) < 0$ yields an unbounded V-shape $\propto |x|$. The remaining two tiers also admit direct finite-scale witnesses without differentiability. At a dormant zero-readout unit $(a, w) = (0, w)$ ($w \neq 0$) in $\mathcal{B} = (e_a, e_w)$, we have $J_h^{+,\mathcal{B}}(0, w)e_w = 0$ and $J_{h,2}^{\mathcal{B}}(0, w)(e_w, e_w) = 0$, whereas $J_{h,2}^{\mathcal{B}}(0, w)(e_a, e_w)(x) = h^{-1}\bigl(\sigma((w + h)x) - \sigma(wx)\bigr) \notin \mathrm{span}\{\sigma(wx)\}$ for $\sigma = \tanh$ with $w + h \neq 0$ and $2w + h \neq 0$ across the two sample points $x_k = kh/w$ ($k \in \{1, 2\}$; letting $r := (w + h)/w$, $|r| \neq 0, 1$ implies $\tanh(2rh)/\tanh(2h) = (\tanh(rh)/\tanh h)(1 + \tanh^2 h)/(1 + \tanh^2(rh)) \neq \tanh(rh)/\tanh h$). On an open active $\JMk{3}$ cone where $\Phi(a, w)(x) = awx$, finite multiplicative rescaling $\bigl((1 + s)a, (1 + s)^{-1}w\bigr)$ ($s > -1$, $s \neq 0$) preserves $\Phi$ identically and realizes exact finite-scale symmetry cancellation via Proposition~\ref{prop:filtration-finite-scale-gauge} (with $v_0 = (a, -(1+s)^{-1}w)$ and $A_{s,h}(\delta a, \delta w) = (\delta a, -(1+s)^{-1}\delta w)$).
\end{remark}

For Theorem~\ref{thm:filtration-tb}, work in the formal $3$-jet algebra $(J^3, \circ_3)$ or on smooth $C^2/C^3$ Principle~2 slices; affine covariant pullback $\tilde{\mathcal{B}} = J_\psi^{-1}\mathcal{B}$ at fixed $h > 0$ is discussed below. Let $\psi = (J_\psi, Q_\psi, C_\psi)$ be a domain $3$-jet reparameterization with $J_\psi \in \mathrm{GL}(E)$ and symmetric $Q_\psi$, setting $\Phi' := \Phi \circ \psi$. Let $\chi = (J_\chi, Q_\chi, C_\chi)$ be a target $3$-jet diffeomorphism with $J_\chi \in \mathrm{GL}(F)$ and symmetric $Q_\chi$ under the left--right jet-equivalence group $\mathcal{A}$.

\begin{theorem}[Intrinsic Jet Filtration]
\label{thm:filtration-tb}
Under Definition~\ref{def:singular-jet-filtration} and the left--right $3$-jet maps $(\psi, \chi)$ above:
\leavevmode
\begin{enumerate}[label=\textup{(\arabic*)},leftmargin=2em,itemsep=2pt]
  \item \emph{Filtration nesting and cokernel invariance:} $K_2^{\mathrm{str}} \subseteq K_2 \subseteq K_1 \subseteq E$. On $E \times E$, $\pi_{C_1}\bigl(D^2\Phi'(u, v)\bigr) = \pi_{C_1}\bigl(D^2\Phi_0(J_\psi u, J_\psi v)\bigr)$ is independent of $Q_\psi$; on $\bigl(K_2^{\mathrm{str}}(\Phi')\bigr)^3$,
  \begin{equation}
  \mathrm{III}_{\mathrm{sing}}(\Phi')(u, v, w) \;=\; \pi_{C_1}\bigl(D^3\Phi_0(J_\psi u,\, J_\psi v,\, J_\psi w)\bigr)
  \end{equation}
  is independent of both $Q_\psi$ and $C_\psi$.
  \item \emph{Left--right $\mathcal{A}$-equivariance:} Domain reparameterization preserves $\im D\Phi' = I_1$, pulls back $K_\bullet(\Phi') = J_\psi^{-1} K_\bullet(\Phi)$, and preserves $r_2^{\Phi'}(u) = r_2^\Phi(J_\psi u)$. Composing with $\chi$ makes $D^2(\chi \circ \Phi')|_{E \times K_1(\Phi')}$ and $D^3(\chi \circ \Phi')|_{(K_2^{\mathrm{str}}(\Phi'))^3}$ equivariant under $\mathrm{GL}(E) \times \mathrm{GL}(F)$ modulo $\im(J_\chi D\Phi_0)$, independently of $Q_\chi$ and $C_\chi$.
  \item \emph{Transversality dichotomy and algebraic gauge confinement:} If $1$-jet transversality holds ($w \mapsto \mathrm{II}_w \in \mathrm{Hom}(K_1, C_1)$ is surjective with $C_1 \neq \{0\}$), then $K_2^{\mathrm{str}} = \{0\}$. Complementarily, every pair $(v_0, A_0) \in E \times L(E, E)$ satisfying $J_0 v_0 = 0$ and $Q_0(w, v_0) = -J_0(A_0 w)$ for all $w \in E$ lies unconditionally in $K_2^{\mathrm{str}}$.
\end{enumerate}
\end{theorem}

To inspect exact symmetries at fixed finite scales $s \neq 0$ and $h > 0$ without taking $s, h \to 0$, let $g_s : E \to E$ satisfy $\Phi(\theta + s g_s(\theta)) = \Phi(\theta)$ for all $\theta \in E$. Set $v_0 := g_s(\theta_0)$, $A_{s,h}(w) := h^{-1}\bigl(g_s(\theta_0 + hw) - g_s(\theta_0)\bigr)$, $d := \theta_0 + hw + s v_0$, and $D_r^+\Phi(\theta)[z] := r^{-1}(\Phi(\theta + r z) - \Phi(\theta))$ for $r \neq 0$.

\begin{proposition}[Finite-Scale Symmetry Difference Identity]
\label{prop:filtration-finite-scale-gauge}
For any map $\Phi : E \to F$ and finite-scale symmetry $\Phi(\theta + s g_s(\theta)) = \Phi(\theta)$ ($s \neq 0$, $h > 0$), every $w \in E$ obeys the exact identities
\begin{equation}
\label{eq:finite-scale-gauge}
  D_s^+\Phi(\theta_0)[v_0] \;=\; 0
  \qquad\text{and}\qquad
  \frac{1}{sh}\,\delta^2_{hw,\, s v_0}\Phi(\theta_0) \;=\; -D_{sh}^+\Phi(d)[A_{s,h}(w)].
\end{equation}
\end{proposition}

Identity~\eqref{eq:finite-scale-gauge} places the mixed finite difference inside $I_1$ \emph{whenever} $D_{sh}^+\Phi(d)[A_{s,h}(w)] \in I_1$, for example when the tangent image stays constant across $d$, or in the Principle~2 limit $s, h \to 0$ yielding $-D\Phi_0(A_0 w) \in I_1$.

\begin{remark}[Principle~2 smooth-slice gauge confinement]
\label{rem:gauge-smooth-slice}
For a $C^2$ map $\Phi$, every jointly $C^2$ continuous neighborhood symmetry $(\alpha, \theta) \mapsto \psi_\alpha(\theta)$ satisfying $\Phi(\psi_\alpha(\theta)) = \Phi(\theta)$ near $\theta_0$ ($\psi_0 = \mathrm{id}$) has infinitesimal generator $v_0 := \partial_\alpha\psi_\alpha(\theta_0)\big|_{\alpha=0} \in K_2^{\mathrm{str}}$. Setting $A_0 := \partial_\alpha D\psi_\alpha(\theta_0)\big|_{\alpha=0} \in L(E, E)$ recovers the algebraic gauge premise of Theorem~\ref{thm:filtration-tb}\textup{(3)} via symmetry of mixed partials.
\end{remark}

Following the chain rule term by term shows why $K_2^{\mathrm{str}}$---and \emph{not} the larger second-jet kernel $K_2$---is the exact domain of a third-order invariant tensor. Under $\Phi' = \Phi \circ \psi$, the second jet picks up $D\Phi_0(Q_\psi(u, v)) \in I_1$, which $\pi_{C_1}$ annihilates everywhere. At third order, however, $D^3(\Phi \circ \psi)(u, v, w)$ picks up not only $D\Phi_0(C_\psi(u, v, w)) \in I_1$, but also three mixed terms of the form $D^2\Phi_0\bigl(Q_\psi(u, v),\, J_\psi w\bigr)$. Because the quadratic chart bend $Q_\psi(u, v)$ can point anywhere in $E$ rather than inside $K_1$, killing all three mixed terms under $\pi_{C_1}$ across arbitrary charts requires $D^2\Phi_0(\tilde{w}, J_\psi w) \in I_1$ for \emph{every} $\tilde{w} \in E$---precisely membership in $K_2^{\mathrm{str}}$.

For fixed-$h$ $\mathcal{B}$-adapted finite-difference jets $\bigl(J_h^{+,\mathcal{B}}, J_{h,2}^{\mathcal{B}}, J_{h,3}^{\mathcal{B}}\bigr)$ and an affine domain chart $\psi(\tilde{\theta}) = \theta_0 + J_\psi\tilde{\theta}$ ($J_\psi \in \mathrm{GL}(E)$), pulling the stencil frame back via $\tilde{\mathcal{B}} := J_\psi^{-1}\mathcal{B}$ ($\tilde{b}_i = J_\psi^{-1} b_i$) preserves every stencil point: $\psi(h\tilde{b}_i) = \theta_0 + h b_i$. Linearity therefore yields $J_h^{+,\tilde{\mathcal{B}}}(\Phi \circ \psi)(0) = J_h^{+,\mathcal{B}}\Phi(\theta_0) \circ J_\psi$ and $J_{h,2}^{\tilde{\mathcal{B}}}(\Phi \circ \psi)(0)(\tilde{u}, \tilde{v}) = J_{h,2}^{\mathcal{B}}\Phi(\theta_0)(J_\psi\tilde{u}, J_\psi\tilde{v})$ (and identically for $J_{h,3}^{\tilde{\mathcal{B}}}$) at fixed $h > 0$, while affine target charts $\chi(y) = c + J_\chi y$ commute directly. Thus parts~\textup{(1)}--\textup{(2)} of Theorem~\ref{thm:filtration-tb} are strictly affine-equivariant at fixed $h > 0$ under $\tilde{\mathcal{B}} = J_\psi^{-1}\mathcal{B}$ (and coordinate-invariant on $(J^3, \circ_3)$ and smooth $C^2/C^3$ Principle~2 slices). Nonlinear charts carry Theorem~\ref{thm:2-1}'s chord-secant shift $S_\Phi$, reducing to $J_0 \circ Q_\psi \in I_1$ inside linear chambers or as $h \to 0^+$.

\begin{figure}[ht]
\centering
\resizebox{0.84\textwidth}{!}{\input{figures/fig2_jet_and_filtration.tex}}
\caption{Intrinsic jet filtration (Chapter~\ref{sec:singular-filtration}): \textbf{(a)}~nested singular jet subspaces $E \supseteq K_1 \supseteq K_2 \supseteq K_2^{\mathrm{str}}$ for the linear jet slot $J_0$, showing active escape ($\mathrm{II}_{\mathrm{sing}} \neq 0$) from $K_1 \setminus K_2$ into $E \setminus K_1$ while Dinh gauge orbits stay in $K_2^{\mathrm{str}}$ (Theorem~\ref{thm:filtration-tb}); \textbf{(b)}~schematic quartic double-well slice illustrating symmetry-breaking descent from the unstable ridge $r = 0$ (Part~B) into a locked active split $r^\star$ (Part~A) under the step-size lock condition $\eta\mu_B \le \frac{1}{2}$.}
\label{fig:jet-and-filtration}
\end{figure}
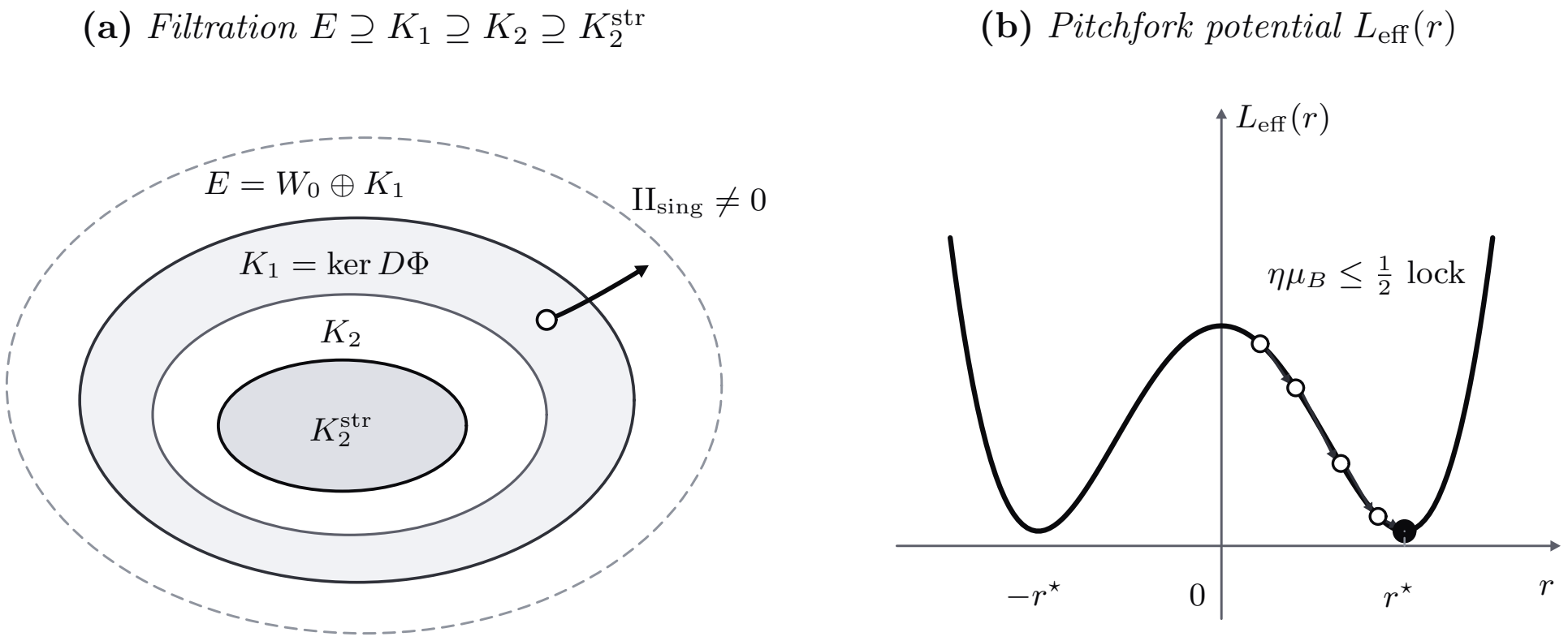

Theorem~\ref{thm:filtration-tb}\textup{(3)} and Proposition~\ref{prop:filtration-finite-scale-gauge} likewise explain why classical Thom--Boardman transversality fails systematically on neural architectures. The algebraic gauge premise ($J_0 v_0 = 0$ and $Q_0(w, v_0) = -J_0(A_0 w)$) places $v_0$ in $K_2^{\mathrm{str}}$ with zero differentiability, while~\eqref{eq:finite-scale-gauge} exposes the exact condition $D_{sh}^+\Phi(d)[A_{s,h}(w)] \in I_1$ separating exact shifted-basepoint cancellation from fixed-stencil mismatch. On a Principle~2 smooth slice (Remark~\ref{rem:gauge-smooth-slice}), differentiating $\Phi(\psi_\alpha(\theta)) \equiv \Phi(\theta)$ supplies $A_0 = \partial_\alpha D\psi_\alpha(\theta_0)\big|_{\alpha=0}$ automatically. Continuous rescaling symmetries \cite{arXiv:1703.04933} therefore stay locked inside $K_2^{\mathrm{str}}$ on $C^2$ strata and smooth chambers, and conditionally at fixed $(s, h)$ on kink-free chambers obeying $D_{sh}^+\Phi(d)[A_{s,h}(w)] \in I_1$, never masquerading as feature-birthing directions (Figure~\ref{fig:jet-and-filtration}(a)). Section~\ref{sec:coupling-eos} next follows active directions once they leave $K_1$, tracking finite-step curvature drift near $2/\eta$ and multidimensional Schur rank birth.

%% file: figures/fig2_jet_and_filtration.tex
\begingroup
\linespread{1.0}\selectfont\normalfont\normalsize
\setlength{\unitlength}{1pt}%
\setlength{\parindent}{0pt}%
\definecolor{ink}{rgb}{0.04,0.04,0.05}%
\definecolor{slate}{rgb}{0.18,0.19,0.22}%
\definecolor{muted}{rgb}{0.24,0.25,0.28}%
\providecommand{\partsc}[1]{}\renewcommand{\partsc}[1]{{\small\color{slate}P{\scriptsize\kern0.05em A\kern0.05em R\kern0.05em T}~#1}}%
\providecommand{\partch}[1]{}\renewcommand{\partch}[1]{{\scalebox{0.90}{\small\itshape\color{slate} #1}}}%
\providecommand{\partnm}[1]{}\renewcommand{\partnm}[1]{{\small\bfseries\color{ink} #1}}%
\providecommand{\ptitle}[2]{}\renewcommand{\ptitle}[2]{{\small\textbf{(#1)}\ \textit{#2}}}%
\providecommand{\flbl}[1]{}\renewcommand{\flbl}[1]{{\small #1}}%
\providecommand{\fbf}[1]{}\renewcommand{\fbf}[1]{{\small\bfseries #1}}%
\providecommand{\fit}[1]{}\renewcommand{\fit}[1]{{\scalebox{0.90}{\small\itshape\color{slate} #1}}}%
\providecommand{\axlbl}[1]{}\renewcommand{\axlbl}[1]{{\footnotesize\color{slate} #1}}%
\providecommand{\fsm}[1]{}\renewcommand{\fsm}[1]{{\footnotesize #1}}%
\providecommand{\fsmbf}[1]{}\renewcommand{\fsmbf}[1]{{\footnotesize\bfseries #1}}%
\vbox to 218.00bp{\hbox to 456.00bp{\color{ink}%
  \begin{picture}(456.00,218.00)(0,0)%
    \put(0,0){\includegraphics[width=456.00bp,height=218.00bp]{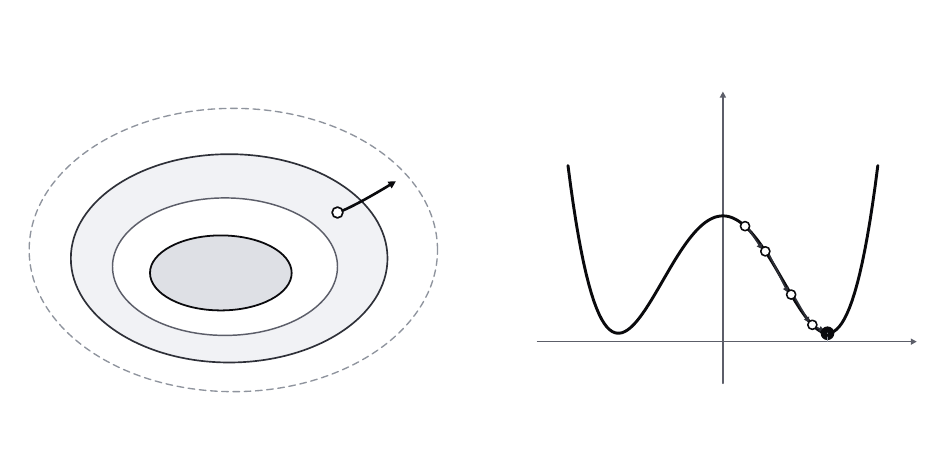}}%
    \put(0.00,194.00){\parbox{224.00bp}{\centering \ptitle{a}{Filtration $E \supseteq K_1 \supseteq K_2 \supseteq K_2^{\mathrm{str}}$}}}
    \put(41.00,151.00){\parbox{110.00bp}{\centering \fsm{$E = W_0 \oplus K_1$}}}
    \put(56.00,129.00){\parbox{96.00bp}{\centering \fsmbf{$K_1 = \ker D\Phi$}}}
    \put(74.00,110.00){\parbox{64.00bp}{\centering \fsm{$K_2$}}}
    \put(74.00,83.50){\parbox{64.00bp}{\centering \fsmbf{$K_2^{\mathrm{str}}$}}}
    \put(186.00,146.00){\parbox{66.00bp}{\raggedright \fsmbf{$\mathrm{II}_{\mathrm{sing}} \neq 0$}}}
    \put(240.00,194.00){\parbox{214.00bp}{\centering \ptitle{b}{Pitchfork potential $L_{\mathrm{eff}}(r)$}}}
    \put(352.00,169.00){\parbox{56.00bp}{\raggedright \fsm{$L_{\mathrm{eff}}(r)$}}}
    \put(326.00,38.00){\parbox{18.00bp}{\raggedleft \fsm{$0$}}}
    \put(383.19,38.00){\parbox{28.00bp}{\centering \fsmbf{$r^\star$}}}
    \put(280.81,38.00){\parbox{32.00bp}{\centering \fsm{$-r^\star$}}}
    \put(418.00,40.00){\parbox{22.00bp}{\raggedleft \fsm{$r$}}}
    \put(361.00,126.00){\parbox{92.00bp}{\raggedright \fsm{$\eta\mu_B \le \tfrac{1}{2}$ lock}}}%
  \end{picture}\hss}\vss}%
\endgroup

%% file: chapters/ch04_third_jet_cascades/index.tex
\input{chapters/ch04_third_jet_cascades/s02_curvature_drift_multidimensional_rank_birth}

%% file: chapters/ch04_third_jet_cascades/s02_curvature_drift_multidimensional_rank_birth.tex
\subsection{Curvature Drift and Rank Birth}
\label{sec:coupling}
\label{sec:coupling-eos}

Once a stage has opened ($D\Phi_\theta u \neq 0$), finite-step training~\textup{(\textbf{T2})} frequently drives top active curvature toward the discrete Nyquist stability ceiling $2/\eta$---the Edge of Stability \cite{arXiv:2103.00065}. In a linear predictor under quadratic loss, curvature stays constant everywhere, so exceeding $2/\eta$ forces immediate divergence. In a nonlinear network~\textup{(\textbf{M2})}, a finite parameter step $s \neq 0$ along a transverse direction $w$ shifts the secant tangent $\varphi(s)$ via the discrete mixed second difference $\mathcal{Q}_{s,h}(w, u)$ while shifting outer loss saturation. An exact finite-step product rule isolates both channels governing whether drift raises or lowers active curvature, before Theorem~\ref{thm:3-1c-discrete-multidim-birth} establishes finite-stencil multidimensional Schur rank birth.

Let $F$ be a finite-dimensional normed vector space, let $B : F \times F \to \mathbb{R}$ be a symmetric bilinear form, and let $c : \mathbb{R} \to \mathbb{R}$ and $\varphi : \mathbb{R} \to F$ be arbitrary maps. Fix a finite step $s \neq 0$, and define the forward difference $\Delta_s^+ f := s^{-1}(f(s) - f(0))$, the secant drift $q_s := \Delta_s^+\varphi$, the midpoint tangent $\varphi_{\mathrm{mid}}(s) := \frac{1}{2}(\varphi(s) + \varphi(0))$, and the active Rayleigh curvature $g_A(s) := c(s)\,B\bigl(\varphi(s),\, \varphi(s)\bigr)$. When $\varphi(s) = D_h\Phi(\theta + sw)[u]$, we have $q_s = \mathcal{Q}_{s,h}(w, u)$ directly.

\begin{theorem}[Finite-Step Third-Jet Curvature Sensitivity]
\label{thm:3-2-coupling}
In the setting above, at any finite step $s \neq 0$:
\leavevmode
\begin{enumerate}[label=\textup{(\arabic*)},leftmargin=2em,itemsep=2pt]
  \item \emph{Exact finite-step product law:}
  \begin{equation}
  \label{eq:discrete-metric-evolution}
  \Delta_s^+ g_A \;=\; (\Delta_s^+ c)\,B\bigl(\varphi(0),\, \varphi(0)\bigr) \;+\; 2\,c(s)\,B\bigl(q_s,\, \varphi_{\mathrm{mid}}(s)\bigr).
  \end{equation}
  \item \emph{Finite-step curvature lowering:} Whenever $\Delta_s^+ c = 0$, $c(s) > 0$, and $s > 0$,
  \begin{equation}
  g_A(s) \;<\; g_A(0) \quad\Longleftrightarrow\quad B\bigl(q_s,\, \varphi_{\mathrm{mid}}(s)\bigr) \;<\; 0.
  \end{equation}
  \item \emph{Affine constant-curvature converse:} Whenever $q_s = 0$ (e.g., an affine model $\Phi$) and $\Delta_s^+ c = 0$, $g_A(s) = g_A(0)$ identically.
  \item \emph{Principle~2 smooth-slice limit:} If $B$ is continuous and $c, \varphi$ are differentiable at $0$ with $\varphi(0) = D\Phi_\theta u$ and $\varphi'(0) = D^2\Phi_\theta(u, w)$, then letting $s \to 0$ in~\eqref{eq:discrete-metric-evolution} recovers
  \begin{equation}
  \label{eq:metric-evolution}
  \left.\frac{d}{ds}\right|_{s=0} g_A(s) \;=\; c'(0)\,B\bigl(D\Phi_\theta u,\, D\Phi_\theta u\bigr) \;+\; 2\,c(0)\,B\bigl(D^2\Phi_\theta(u, w),\, D\Phi_\theta u\bigr).
  \end{equation}
\end{enumerate}
\end{theorem}

Equations~\eqref{eq:discrete-metric-evolution}--\eqref{eq:metric-evolution} separate the two channels that cool active curvature during training: outer-loss margin attenuation $(\Delta_s^+ c)\,B(\varphi(0), \varphi(0))$ and architectural second-jet recoil $2 c(s)\,B(q_s, \varphi_{\mathrm{mid}}(s))$.
On a Principle~2 smooth slice, for softmax cross-entropy $\ell_{\mathrm{CE}}(z) = \log(\sum_c e^{z_c}) - z_y$ with $p_y \in (0, 1)$, write $v := D\Phi_\theta w$ on the diagonal $u = w$. The outer-loss derivative specializes to Amari's skewness tensor $T_{\mathrm{Amari}}(v, v, v)$. For any confident state $p_y > \frac{1}{2}$ and margin-increasing direction $v_y > \max_{c \neq y} v_c$ ($\bar{d} := v_y - \max_{c \neq y} v_c > 0$), it obeys the sharp algebraic bound
\[
  T_{\mathrm{Amari}}(v, v, v) \;\le\; -p_y(1 - p_y)(2p_y - 1)\bar{d}^3 \;<\; 0,
\]
matching binary logistic cross-entropy $\mu(1 - \mu)(1 - 2\mu)(v_y - v_{\neq y})^3$ at $C = 2$.
Moreover, direct finite-step softmax reweighting establishes strict Bregman monotonicity $\Delta_s^+ D^2\ell_{\mathrm{CE}}(z)[v, v] < 0$ for every finite $s > 0$ without path differentiation (Appendix~\ref{app:coupling}). Together with the $2/\eta$ stability ceiling and discrete Gauss--Newton contraction in Part~IV and Chapter~\ref{sec:finite-operating-windows}, \eqref{eq:discrete-metric-evolution} governs finite-step self-stabilization, while part~\textup{(3)} shows why linear squared-loss surrogates cannot self-stabilize.

To prove multidimensional rank birth directly across smooth regions and nonsmooth $\JMk{3}$ kinks without differentiability or open-ball remainder radii, we formulate the discrete metric, Schur complement, and cokernel second-jet operator at fixed stencil scale $h > 0$. The smooth $C^{2,1}$ pullback rank jump then follows via Principle~2 as $h \to 0^+$.

Let $E, F$ be finite-dimensional real normed spaces, let $\Phi : E \to F$ be an arbitrary map (with zero continuity or differentiability assumptions), and fix $\theta_0 \in E$. Let $B : E \to \mathrm{Sym}^2(F)$ be a family of symmetric bilinear forms with $B_0 := B(\theta_0) \succ 0$. When $B_0$ is positive semidefinite with a fixed gauge nullspace $\ker B_0 \subseteq \ker B(\theta)$ (such as $\mathcal{I}\mathbf{1} = 0$), pass to $F / \ker B_0$. Write $\langle y_1, y_2\rangle_{B_0} := B_0(y_1, y_2)$ and $\|y\|_{B_0} := \sqrt{B_0(y, y)}$. Fix a finite stencil scale $h > 0$, a step $t \neq 0$, and a basis (or orthonormal frame) $\mathcal{B} = (e_1, \dots, e_p)$ of $E$ ($p = \dim E$). Under Axiom~\textup{(\textbf{M1})}, scalar activations act coordinatewise per unit, making the \emph{inter-unit fiber decomposition} across the $m$ parallel hidden units canonical. Within each unit's input space $w_j \in \mathbb{R}^{d_{\mathrm{in}}}$ ($d_{\mathrm{in}} \ge 2$), the basis-extended linear operators $J_h^{\mathcal{B}}, \mathcal{Q}_{t,h}^{\mathcal{B}}, g_{A,h}^{\mathcal{B}}, J_h^{+,\mathcal{B}}, J_{h,2}^{\mathcal{B}}$ below are indexed by the chosen frame $\mathcal{B}$ (we suppress the superscript $\mathcal{B}$ when the frame is fixed); their affine covariant transformation laws follow immediately after Definition~\ref{def:discrete-rank-birth}.

\begin{definition}[Finite-Stencil Secant, Second-Jet, and Forward-Newton Operators]
\label{def:discrete-rank-birth}
In the setting above, for $\theta, u, v, v_1, v_2, z_1, z_2 \in E$:
\begin{enumerate}[label=\textup{(\arabic*)},leftmargin=2em,itemsep=4pt]
  \item \emph{Centered directional operators:}
  \begin{align}
  D_h\Phi(\theta)[v] &\;:=\; \frac{\Phi(\theta + h v) - \Phi(\theta - h v)}{2 h}, \nonumber\\
  \mathcal{Q}_{t, h}(u, v) &\;:=\; \frac{D_h\Phi(\theta_0 + t u)[v] - D_h\Phi(\theta_0)[v]}{t}, \\
  g_{A, h}^{\mathrm{dir}}(\theta)[v_1, v_2] &\;:=\; B(\theta)\bigl(D_h\Phi(\theta)[v_1],\, D_h\Phi(\theta)[v_2]\bigr). \nonumber
  \end{align}
  \item \emph{Basis-$\mathcal{B}$ linear extensions and metric:} On $\mathcal{B} = (e_1, \dots, e_p)$, define $J_h(\theta), \mathcal{Q}_{t,h}(u) \in \mathrm{Lin}(E, F)$, $g_{A,h}(\theta)$, and $K_1^{(h)} := \ker J_h(\theta_0)$ by
  \begin{align}
  J_h(\theta)\!\left(\sum_{j=1}^p c_j e_j\right) &\;:=\; \sum_{j=1}^p c_j\,D_h\Phi(\theta)[e_j], \qquad
  \mathcal{Q}_{t, h}(u) \;:=\; \frac{J_h(\theta_0 + t u) - J_h(\theta_0)}{t}, \\
  g_{A, h}(\theta)[z_1, z_2] &\;:=\; B(\theta)\bigl(J_h(\theta) z_1,\, J_h(\theta) z_2\bigr).
  \end{align}
  \item \emph{Forward-difference Newton operators:} With basis-$\mathcal{B}$ linear extensions $J_h^{+,\mathcal{B}}$ and $J_{h,2}^{\mathcal{B}}$, set
  \begin{align}
  D_h^+\Phi(\theta)[v] &\;:=\; h^{-1}\delta_{hv}\Phi(\theta),
  \qquad
  \mathcal{Q}_{t,h}^+(u, v) \;:=\; \frac{D_h^+\Phi(\theta_0 + tu)[v] - D_h^+\Phi(\theta_0)[v]}{t}, \nonumber\\
  J_{h,2}(\theta_0)[u, v] &\;:=\; \mathcal{Q}_{h,h}^+(u, v) \;=\; h^{-2}\delta^2_{hu, hv}\Phi(\theta_0).
  \end{align}
\end{enumerate}
\end{definition}

Equivalently, $\mathcal{Q}_{t, h}(u, v) = (2th)^{-1}\delta^2_{t u,\, 2 h v}\Phi(\theta_0 - h v)$ and $\mathcal{Q}_{t,h}^+(u, v) = (th)^{-1}\delta^2_{tu, hv}\Phi(\theta_0)$. We refer to $D_h\Phi$, $\mathcal{Q}_{t,h}$, $g_{A,h}^{\mathrm{dir}}$, $J_h^{\mathcal{B}}$, $\mathcal{Q}_{t,h}^{\mathcal{B}}$, $g_{A,h}^{\mathcal{B}}$, and $K_1^{(h)}$ as the centered finite-stencil directional secant, centered discrete mixed second difference, directional Rayleigh kernel, frame-indexed secant Jacobian, discrete mixed-jet operator, discrete Gauss--Newton/Fisher metric, and discrete singular kernel, respectively. In general, $v \mapsto D_h\Phi(\theta)[v]$ is odd ($D_h\Phi(\theta)[-v] = -D_h\Phi(\theta)[v]$) and basis-free, yet nonlinear across kinks, so $g_{A,h}^{\mathrm{dir}}$ is a positive-semidefinite kernel rather than a bilinear form. Extending linearly on $\mathcal{B}$ gives a genuine bilinear metric $g_{A,h} = g_{A,h}^{\mathcal{B}}$ with well-defined rank and Schur complement. At fixed $h > 0$, $J_h^{\mathcal{B}}, \mathcal{Q}_{t,h}^{\mathcal{B}}, g_{A,h}^{\mathcal{B}}, J_h^{+,\mathcal{B}}, J_{h,2}^{\mathcal{B}}$ are explicitly frame-indexed, and satisfy exact \emph{affine covariant frame pullback}: under any orthogonal or invertible linear (more generally, affine $\psi(\tilde{\theta}) = b + J_\psi\tilde{\theta}$) change of input or parameter coordinates $\theta = J_\psi\tilde{\theta}$ ($J_\psi : \tilde{E} \xrightarrow{\sim} E$), pulling the stencil frame back covariantly via $\tilde{\mathcal{B}} = J_\psi^{-1}\mathcal{B}$ ($\tilde{e}_j := J_\psi^{-1} e_j$, specializing to $\tilde{\mathcal{B}} = Q^\top\mathcal{B}$ for orthogonal rotations $Q$ on $\mathbb{R}^{d_{\mathrm{in}}}$) satisfies $D_h(\Phi \circ J_\psi)(\tilde{\theta})[\tilde{e}_j] = D_h\Phi(J_\psi\tilde{\theta})[e_j]$ and hence yields, without sending $h \to 0^+$,
\begin{equation*}
  J_h^{\tilde{\mathcal{B}}}(\Phi \circ J_\psi)(\tilde{\theta})
  \;=\; J_h^{\mathcal{B}}\Phi(J_\psi\tilde{\theta}) \circ J_\psi,
  \qquad
  \mathcal{Q}_{t,h}^{\tilde{\mathcal{B}}}(\Phi \circ J_\psi)(\tilde{\theta}_0; \tilde{u})
  \;=\; \mathcal{Q}_{t,h}^{\mathcal{B}}\Phi(J_\psi\tilde{\theta}_0; J_\psi\tilde{u}) \circ J_\psi,
\end{equation*}
and identically $J_h^{+,\tilde{\mathcal{B}}}(\Phi \circ J_\psi)(\tilde{\theta}) = J_h^{+,\mathcal{B}}\Phi(J_\psi\tilde{\theta}) \circ J_\psi$ and $J_{h,2}^{\tilde{\mathcal{B}}}(\Phi \circ J_\psi)(\tilde{\theta})[\tilde{u}, \tilde{v}] = J_{h,2}^{\mathcal{B}}\Phi(J_\psi\tilde{\theta})[J_\psi\tilde{u}, J_\psi\tilde{v}]$. Writing $\tilde{B}(\tilde{\theta}) := B(J_\psi\tilde{\theta})$, the pulled-back metric obeys $\tilde{g}_{A,h}^{\tilde{\mathcal{B}}}(\tilde{\theta})[\tilde{z}_1, \tilde{z}_2] = g_{A,h}^{\mathcal{B}}(J_\psi\tilde{\theta})[J_\psi\tilde{z}_1, J_\psi\tilde{z}_2]$, preserving the singular kernel ($\tilde{K}_1^{(h)} = J_\psi^{-1} K_1^{(h)}$), all Gram matrices on pulled-back bases $(J_\psi^{-1} w_i, J_\psi^{-1} v_j)$, Schur complements $S_{VV}(t)$, Loewner sandwiches, and rank-birth counts $\operatorname{rank} g_{A,h}^{\mathcal{B}} + r_2$ identically at fixed $h > 0$ (with norm constants $c_0, \varepsilon_0, \kappa_{\mathrm{birth}}$ unchanged for orthogonal $J_\psi = Q$, or when $\tilde{E}$ carries the pulled-back norm $\|J_\psi\cdot\|_E$). Furthermore, the forward operators obey the exact second-order Newton expansion
\begin{equation*}
  \Phi(\theta_0 + 2hu) \;=\; \Phi(\theta_0) \;+\; 2h\,D_h^+\Phi(\theta_0)[u] \;+\; h^2\,J_{h,2}(\theta_0)[u, u],
\end{equation*}
and, setting $g_v(s) := D_h^+\Phi(\theta_0 + su)[v]$ with third divided difference $g_v[0, h, t] := (t - h)^{-1}\bigl(\mathcal{Q}_{t,h}^+(u, v) - \mathcal{Q}_{h,h}^+(u, v)\bigr)$, the exact remainder identity
\begin{equation}
  \label{eq:newton-third-divdiff}
  \mathcal{Q}_{t,h}^+(u, v) - J_{h,2}(\theta_0)[u, v] \;=\; (t - h)\,g_v[0, h, t]
  \qquad (t \neq 0, h).
\end{equation}

\begin{definition}[Discrete Cokernel Projection and Second-Jet Form]
\label{def:discrete-schur-porteous-frame}
Under Definition~\ref{def:discrete-rank-birth}, let $W_0, V_2 \subseteq E$ be subspaces ($r_1 := \dim W_0 \ge 0$, $r_2 := \dim V_2 \ge 1$) such that $J_h(\theta_0)|_{W_0}$ is coercive: $\|J_h(\theta_0) w\|_{B_0} \ge c_0\|w\|$ for all $w \in W_0$ and some $c_0 > 0$ (vacuous when $W_0 = \{0\}$). Set $I_1^{(h)} := J_h(\theta_0)(W_0)$ and $C_1^{(h)} := F / I_1^{(h)}$ with quotient map $\pi_{C_1^{(h)}} : F \to C_1^{(h)}$, and let $P_\parallel : F \to I_1^{(h)}$ and $P_\perp : F \to (I_1^{(h)})^{\perp_{B_0}}$ be the unique $B_0$-orthogonal projections, so $\|P_\perp y\|_{B_0} = \inf_{y_1 \in I_1^{(h)}}\|y - y_1\|_{B_0} = \|\pi_{C_1^{(h)}}(y)\|_{B_0}$. For each $v \in E$, decompose uniquely
\begin{equation}
  \mathcal{Q}_{t, h}(u) v \;=\; J_h(\theta_0)\,w_{\star, t, h}(v) \;+\; q_{\perp, t, h}(v),
  \qquad w_{\star, t, h}(v) \in W_0,\quad q_{\perp, t, h}(v) := P_\perp \mathcal{Q}_{t, h}(u) v,
\end{equation}
and define the \emph{discrete cokernel second-jet form} $\mathrm{II}_{u, t, h} := \pi_{C_1^{(h)}} \circ \mathcal{Q}_{t, h}(u)|_{K_1^{(h)}} : K_1^{(h)} \to C_1^{(h)}$.
\end{definition}

Before imposing quantitative regime constants, we isolate the unconditional finite-stencil awakening and Schur identities holding with zero regularity assumptions.

\begin{proposition}[Exact Finite-Stencil Awakening and Discrete Schur Identity]
\label{prop:3-1a-discrete-awakening-schur}
Under Definitions~\ref{def:discrete-rank-birth}--\ref{def:discrete-schur-porteous-frame}, fix $u \in E$, $h > 0$, and $t \neq 0$.
\leavevmode
\begin{enumerate}[label=\textup{(\arabic*)},leftmargin=2em,itemsep=2pt]
  \item \emph{Basis-free awakening:} Every $v \in E$ satisfies
  \begin{equation}
  \label{eq:discrete-secant-awakening}
  D_h\Phi(\theta_0 + t u)[v] \;=\; D_h\Phi(\theta_0)[v] \;+\; t\,\mathcal{Q}_{t, h}(u, v),
  \end{equation}
  with $\mathcal{Q}_{t,h}(u, v) = \frac{1}{2 t h}\bigl(\delta^2_{t u,\, h v}\Phi(\theta_0) + \delta^2_{t u,\, h v}\Phi(\theta_0 - h v)\bigr)$ (and $\mathcal{Q}_{h,h}(u,v) = \frac{1}{2h^2}\delta^2_{hu, 2hv}\Phi(\theta_0 - hv)$ at $t = h$). In operator form, $J_h(\theta_0 + tu) = J_h(\theta_0) + t\,\mathcal{Q}_{t,h}(u)$ and $J_h(\theta_0 + tu) V_B = t\,\mathcal{Q}_{t,h}(u) V_B$ whenever $J_h(\theta_0) V_B = 0$.
  \item \emph{Directional Rayleigh growth:} If $D_h\Phi(\theta_0)[v] = 0$, then $g_{A,h}^{\mathrm{dir}}(\theta_0)[v, v] = 0$ and $g_{A,h}^{\mathrm{dir}}(\theta_0 + tu)[v, v] = t^2 B(\theta_0 + tu)\bigl(\mathcal{Q}_{t,h}(u, v),\, \mathcal{Q}_{t,h}(u, v)\bigr)$. More generally, if $\|D_h\Phi(\theta_0)[v]\|_{B_0} \le \varepsilon_{\mathrm{dir}}$ and $\lambda_B B_0 \preceq B(\theta_0 + tu) \preceq \Lambda_B B_0$ ($0 < \lambda_B \le \Lambda_B$), then
  \begin{equation}
  \lambda_B\,\bigl(|t|\,\|\mathcal{Q}_{t,h}(u, v)\|_{B_0} - \varepsilon_{\mathrm{dir}}\bigr)_+^2
  \;\le\; g_{A,h}^{\mathrm{dir}}(\theta_0 + t u)[v, v]
  \;\le\; \Lambda_B\,\bigl(|t|\,\|\mathcal{Q}_{t,h}(u, v)\|_{B_0} + \varepsilon_{\mathrm{dir}}\bigr)^2.
  \end{equation}
  \item \emph{Exact discrete Schur minimum:} For every $v \in K_1^{(h)}$, the quadratic form $w \mapsto B_0\bigl(J_h(\theta_0) w + t\,\mathcal{Q}_{t,h}(u) v,\, J_h(\theta_0) w + t\,\mathcal{Q}_{t,h}(u) v\bigr)$ achieves its unique minimum over $W_0$ at $w = -t\,w_{\star, t, h}(v)$, equal to $t^2\,\|q_{\perp, t, h}(v)\|_{B_0}^2 = t^2\,\|\pi_{C_1^{(h)}}(\mathcal{Q}_{t,h}(u) v)\|_{B_0}^2$.
\end{enumerate}
\end{proposition}

To lift Proposition~\ref{prop:3-1a-discrete-awakening-schur} to simultaneous rank-$r_2$ metric birth across $W_0 \oplus V_2$, assume there exist constants $0 < \lambda_B \le \Lambda_B < \infty$, $\varepsilon_0 \ge 0$, $\alpha_\parallel, \alpha_\perp, \beta_V \ge 0$, and $\kappa_{\mathrm{birth}} > 0$ obeying
\begin{align*}
  \lambda_B B_0(y, y) &\le B(\theta_0 + t u)(y, y) \le \Lambda_B B_0(y, y) && (\forall\,y \in F), \\
  \|P_\parallel \mathcal{Q}_{t,h}(u) w\|_{B_0} &\le \alpha_\parallel \|J_h(\theta_0) w\|_{B_0}, \quad
  \|P_\perp \mathcal{Q}_{t,h}(u) w\|_{B_0} \le \alpha_\perp \|J_h(\theta_0) w\|_{B_0} && (\forall\,w \in W_0), \\
  \|J_h(\theta_0) v\|_{B_0} &\le \varepsilon_0 \|v\|, \quad
  \|q_{\perp, t, h}(v)\|_{B_0} \ge \kappa_{\mathrm{birth}}\|v\| && (\forall\,v \in V_2), \\
  \|P_\parallel \mathcal{Q}_{t,h}(u) v\|_{B_0} &\le \beta_V \|q_{\perp, t, h}(v)\|_{B_0} && (\forall\,v \in V_2),
\end{align*}
taking $\alpha_\parallel = \alpha_\perp = 0$ when $W_0 = \{0\}$. Define $a_1 := 1 - |t|\alpha_\parallel$, $a_2 := |t|\alpha_\perp$, and $\Gamma_+ := \sqrt{(1 + |t|\alpha_\perp \beta_V)^2 + t^2 \alpha_\parallel^2 \beta_V^2} \ge 1$, and assume the discrete birth margin
\begin{equation}
  \label{eq:discrete-birth-margin}
  |t|\,(\alpha_\parallel + \alpha_\perp \beta_V) \;<\; 1,
  \qquad
  \varepsilon_0 \;<\; \gamma\,\kappa_{\mathrm{birth}}\,|t|,
  \qquad
  \gamma \;:=\; \frac{a_1 - a_2 \beta_V}{\sqrt{a_1^2 + a_2^2}} \;>\; 0.
\end{equation}
Fix bases $(w_1, \dots, w_{r_1})$ of $W_0$ and $(v_1, \dots, v_{r_2})$ of $V_2$. Let $G_h(t)$ be the $(r_1 + r_2) \times (r_1 + r_2)$ Gram matrix of $g_{A,h}(\theta_0 + tu)$ on $(w_i, v_j)$, with Schur complement $S_{VV}(t) := G_{VV}(t) - G_{VW}(t) G_{WW}(t)^{-1} G_{WV}(t)$ (taking $S_{VV} := G_{VV}$ and $\det G_{WW}(0) := 1$ when $r_1 = 0$), let $G_{WW}(0)$ be the Gram matrix of $g_{A,h}(\theta_0)$ on $(w_i)$, and set $(G_{\mathrm{II}, t, h})_{ij} := B_0\bigl(q_{\perp, t, h}(v_i),\, q_{\perp, t, h}(v_j)\bigr)$.

\begin{theorem}[Smoothness-Free Finite-Stencil Multidimensional Rank Birth]
\label{thm:3-1c-discrete-multidim-birth}
Under Definitions~\ref{def:discrete-rank-birth}--\ref{def:discrete-schur-porteous-frame} and the quantitative hypotheses~\eqref{eq:discrete-birth-margin} above, we have $W_0 \cap V_2 = \{0\}$, $G_{WW}(t) \succ 0$, $g_{A,h}(\theta_0 + tu) \succ 0$ on $W_0 \oplus V_2$, and:
\leavevmode
\begin{enumerate}[label=\textup{(\arabic*)},leftmargin=2em,itemsep=2pt]
  \item \emph{Exact Schur Rayleigh sandwich and joint coercivity:} For every $v \in V_2$,
  \begin{multline}
  \label{eq:discrete-schur-sandwich}
  \lambda_B\,\bigl(\gamma\,|t|\,\|q_{\perp, t, h}(v)\|_{B_0} - \varepsilon_0\,\|v\|\bigr)^2
  \;\le\; \min_{w \in W_0} g_{A,h}(\theta_0 + t u)[w + v,\, w + v] \\
  \;\le\; \Lambda_B\,\bigl(\Gamma_+\,|t|\,\|q_{\perp, t, h}(v)\|_{B_0} + \varepsilon_0\,\|v\|\bigr)^2.
  \end{multline}
  When $V_2 \subseteq K_1^{(h)}$ ($\varepsilon_0 = 0$), \eqref{eq:discrete-schur-sandwich} yields the quadratic floor $\lambda_B \gamma^2 \kappa_{\mathrm{birth}}^2 t^2 \|v\|^2$, and on $W_0 \oplus V_2$, $\|J_h(\theta_0 + tu)(w + v)\|_{B_0} \ge \max\bigl(\gamma|t|\|q_{\perp,t,h}(v)\|_{B_0},\, \frac{\gamma a_1}{\beta_V + \gamma}\|J_h(\theta_0) w\|_{B_0}\bigr)$.
  \item \emph{Gram-determinant birth and rank jump:} When $V_2 \subseteq K_1^{(h)}$ ($\varepsilon_0 = 0$), $\det G_{\mathrm{II}, t, h} > 0$, $\lambda_B \gamma^2 t^2 G_{\mathrm{II}, t, h} \preceq S_{VV}(t) \preceq \Lambda_B \Gamma_+^2 t^2 G_{\mathrm{II}, t, h}$, and
  \begin{multline}
  \label{eq:discrete-gram-det}
  \lambda_B^{r_1 + r_2}\,a_1^{2 r_1}\,\gamma^{2 r_2}\,t^{2 r_2}\,\det G_{WW}(0)\,\det G_{\mathrm{II}, t, h}
  \;\le\; \det G_h(t) \\
  \;\le\; \Lambda_B^{r_1 + r_2}\,\bigl((1 + |t|\alpha_\parallel)^2 + t^2 \alpha_\perp^2\bigr)^{r_1}\,\Gamma_+^{2 r_2}\,t^{2 r_2}\,\det G_{WW}(0)\,\det G_{\mathrm{II}, t, h}.
  \end{multline}
  In particular, if $E = W_0 \oplus K_1^{(h)}$, then $\operatorname{rank} g_{A,h}(\theta_0 + tu) \ge \operatorname{rank} g_{A,h}(\theta_0) + r_2$ with respect to $\mathcal{B}$.
  \item \emph{Approximate-kernel eigenvalue separation:} If $\varepsilon_0 > 0$ obeys $\varepsilon_0 < \frac{\sqrt{\lambda_B}}{1 + \sqrt{\lambda_B}}\,\gamma\,\kappa_{\mathrm{birth}}\,|t|$ and $(v_1, \dots, v_{r_2})$ is orthonormal in a Euclidean norm inducing $\|\cdot\|$ on $V_2$, then
  \begin{equation*}
    \lambda_{\min}\bigl(S_{VV}(t)\bigr) \;\ge\; \lambda_B\bigl(\gamma\,\kappa_{\mathrm{birth}}\,|t| - \varepsilon_0\bigr)^2 \;>\; \varepsilon_0^2 \;\ge\; \lambda_{\max}\bigl(S_{VV}(0)\bigr).
  \end{equation*}
\end{enumerate}
\end{theorem}

In Theorem~\ref{thm:3-1c-discrete-multidim-birth}, strict positive definiteness $G_{WW}(t) \succ 0$ is derived from $G_{WW}(0) \succ 0$ and $a_1 > 0$, never assumed. Moreover, $\gamma^2 \ge \frac{1}{5}$ whenever $|t|(\alpha_\parallel + \alpha_\perp\max(\beta_V, 1)) \le \frac{1}{2}$, and $\det G_{\mathrm{II}, t, h} \ge \kappa_{\mathrm{birth}}^{2 r_2}\det M_V$ whenever $\|\cdot\|$ on $V_2$ is induced by an inner product with Gram matrix $M_V$.

Specializing Theorem~\ref{thm:3-1c-discrete-multidim-birth} to the isotropic Euclidean frame setting ($B \equiv \langle\cdot,\cdot\rangle_2$ on $\mathbb{R}^n$) yields clean explicit frame bounds. Given frames $V_A \in \mathbb{R}^{p \times r_A}$ and $V_B \in \mathbb{R}^{p \times r_B}$, set $A_0 := J_h(\theta_0) V_A$, $E_A := \mathcal{Q}_{t,h}(u) V_A$, $A_t := A_0 + t E_A$, $B_Q := \mathcal{Q}_{t,h}(u) V_B$, $B_t := t B_Q$, $P_\perp(A) := I_n - A(A^\top A)^{-1} A^\top$, and $S(A, B) := B^\top P_\perp(A) B$.

\begin{corollary}[Isotropic Euclidean Frame Rank Jump]
\label{cor:3-1c-isotropic-frame}
In the Euclidean frame setting above, assume $J_h(\theta_0) V_B = 0$, $A_0^\top A_0 \succ 0$, and $|t|\|E_A x\|_2 \le \delta\|A_0 x\|_2$ ($\forall x \in \mathbb{R}^{r_A}$, $0 \le \delta < 1$). Then $A_t^\top A_t \succ 0$. Assume further $c_2\|y\|_2 \le \|P_\perp(A_0) B_Q y\|_2$ and $\|B_Q y\|_2 \le L_2\|y\|_2$ ($\forall y \in \mathbb{R}^{r_B}$), with $c_2 > 0$ and $\delta L_2 < (1 - \delta)c_2$. Then $S(A_0, B_Q) \succ 0$, $S(A_t, B_t) \succ 0$, the frame rank jumps exactly from $\operatorname{rank}(J_h(\theta_0)[V_A, V_B]) = r_A$ to $\operatorname{rank}(J_h(\theta_0 + tu)[V_A, V_B]) = r_A + r_B$, and
\begin{equation*}
  t^2\Bigl(c_2 - \frac{\delta}{1 - \delta}\,L_2\Bigr)^2
  \;\le\; \frac{y^\top S(A_t, B_t)\,y}{\|y\|_2^2}
  \;\le\; t^2 L_2^2
  \qquad (\forall\,y \neq 0).
\end{equation*}
\end{corollary}

Whenever $\|B_Q y\|_2 \le \kappa_B \|P_\perp(A_0) B_Q y\|_2$ and $\delta\kappa_B < 1 - \delta$, Appendix~\ref{app:coupling} upgrades Corollary~\ref{cor:3-1c-isotropic-frame} to a two-sided Loewner and determinant sandwich with factors $\rho_{\mathrm{lo}} := 1 - \delta\kappa_B / (1 - \delta)$ and $\rho_{\mathrm{hi}} := 1 + \delta\kappa_B$.

Next we connect the finite-stencil theory to a reference $2$-jet $(D\Phi_0, D^2\Phi_0)$---which in Proposition~\ref{prop:3-1d-finite-h-cramer} may be instantiated by any reference $2$-jet operator pair $(J_{\mathrm{ref}}, Q_{\mathrm{ref}})$, whether a coarse/base finite stencil or a Principle~2 smooth reference $2$-jet---both unconditionally at finite $h > 0$ (Proposition~\ref{prop:3-1d-finite-h-cramer}) and in the Principle~2 limit $h \to 0^+$, $t \to 0$ (Corollary~\ref{cor:3-1e-smooth-slice-recovery}). On finite-dimensional $E = W_0 \oplus K_1$ ($K_1 = \ker D\Phi_0$) and $F$, suppose $B_0 := D^2\ell \succ 0$, $D\Phi_0|_{W_0}$ is coercive ($\|D\Phi_0 w\| \ge c_0\|w\|$, $c_0 > 0$), and $D^2\Phi_0(u, v) = D\Phi_0 w_\star(v) + q_\perp(v)$ with $w_\star(v) \in W_0$ and $B_0(D\Phi_0 w, q_\perp(v)) = 0$ for all $w \in W_0$. Let $V_2 \subseteq K_1$ ($\dim V_2 = r_2(u) < \infty$) be uniformly transverse along $u$: there exist $c_2, L_2 > 0$ and a continuous linear map $P_{\perp,0} : F \to F$ satisfying $P_{\perp,0}|_{D\Phi_0(W_0)} = 0$, $\|P_{\perp,0}\|_{\mathrm{op}} \le 1$, $\|P_{\perp,0} D^2\Phi_0(u, v)\| \ge c_2\|v\|$, and $\|D^2\Phi_0(u, v)\| \le L_2\|v\|$ on $V_2$.

\begin{proposition}[Limit-Free Finite-$h$ Cramer Positivity]
\label{prop:3-1d-finite-h-cramer}
At any fixed finite $h > 0$ and $t \neq 0$ under the reference setup above, suppose there exist constants $C_{1,h}, C_{2,h}, M_{1,h}, M_{2,h} \ge 0$ obeying $\|J_h(\theta_0) z - D\Phi_0 z\| \le C_{1,h} h\|z\|$ on $W_0 + V_2$, $\|\mathcal{Q}_{t,h}(u) w\| \le M_{1,h}\|w\|$ on $W_0$, and $\|\mathcal{Q}_{t,h}(u) v - D^2\Phi_0(u, v)\| \le (C_{2,h} h + M_{2,h}|t|)\|v\|$ on $V_2$. Define
\begin{equation*}
  e_W \;:=\; C_{1,h} h + M_{1,h}|t|,
  \qquad
  e_V \;:=\; C_{1,h} h + C_{2,h}|t|h + M_{2,h} t^2.
\end{equation*}
Whenever $e_W < c_0$, $e_V < c_2|t|$, and the $2 \times 2$ Cramer inequality
\begin{equation*}
  (L_2|t| + e_V)\,e_W \;<\; (c_0 - e_W)(c_2|t| - e_V)
\end{equation*}
holds, every nonzero $w + v \in W_0 \oplus V_2$ satisfies $J_h(\theta_0 + tu)(w + v) \neq 0$ and $B_0\bigl(J_h(\theta_0 + tu)(w + v),\, J_h(\theta_0 + tu)(w + v)\bigr) > 0$. If additionally $\lambda_B B_0 \preceq B(\theta_0 + tu)$ ($\lambda_B > 0$), then $g_{A,h}(\theta_0 + tu)[w + v, w + v] \ge \lambda_B B_0\bigl(J_h(\theta_0 + tu)(w + v),\, J_h(\theta_0 + tu)(w + v)\bigr) > 0$.
\end{proposition}

Proposition~\ref{prop:3-1d-finite-h-cramer} operates strictly at finite $h > 0$ without sending $h \to 0^+$; explicit discrepancy bounds appear in Appendix~\ref{app:coupling}. On the forward stencil $\mathcal{Q}_{t,h}^+$ at $t \neq 0, h$, identity~\eqref{eq:newton-third-divdiff} directly yields $C_{2,h} = C_2' + M_3$ and $M_{2,h} = M_3$ whenever $\|g_v[0, h, t]\| \le M_3\|v\|$ and $\|J_{h,2}(\theta_0)[u, v] - D^2\Phi_0(u, v)\| \le C_2' h\|v\|$.

\begin{corollary}[Principle~2 Smooth-Slice Pullback Recovery]
\label{cor:3-1e-smooth-slice-recovery}
Under the reference setup above, assume further that $B(\theta)$ is continuous at $\theta_0$ and that for some $\delta_R > 0$ and $M_1, M_2 \ge 0$, $\Phi$ is Fr\'echet differentiable at $\theta_0$ and at $\theta_0 + tu$ for all $0 < |t| < \delta_R$, with first-jet remainder $R_t(w + v) := D\Phi_{\theta_0 + tu}(w + v) - (D\Phi_0 w + t\,D^2\Phi_0(u, v))$ obeying $\|R_t(w + v)\| \le M_1|t|\|w\| + M_2 t^2\|v\|$ on $W_0 \oplus V_2$. Let $g_A(\theta)[z, z] := B(\theta)(D\Phi_\theta z, D\Phi_\theta z)$. Independently of $\mathcal{B}$, there exists $t_{\mathrm{birth}} \in (0, \delta_R]$ such that for every fixed $0 < |t| < t_{\mathrm{birth}}$:
\leavevmode
\begin{enumerate}[label=\textup{(\arabic*)},leftmargin=2em,itemsep=2pt]
  \item As $h \to 0^+$, $J_h(\theta_0) \to D\Phi_0$, $J_h(\theta_0 + tu) \to D\Phi_{\theta_0 + tu}$, $\mathcal{Q}_{t,h}(u) \to \mathcal{Q}_t(u) := t^{-1}(D\Phi_{\theta_0 + tu} - D\Phi_0)$, and $\varepsilon_0(h) \to 0$.
  \item For $r_2(u) = 0$, $G_{WW}(t) \succ 0$ gives $\operatorname{rank} g_A(\theta_0 + tu) \ge \operatorname{rank} g_A(\theta_0)$; for $r_2(u) \ge 1$, Theorem~\ref{thm:3-1c-discrete-multidim-birth} applies for all small $h > 0$, giving $g_A(\theta_0 + tu) \succ 0$ on $W_0 \oplus V_2$ and $\operatorname{rank} g_A(\theta_0 + tu) \ge \operatorname{rank} g_A(\theta_0) + r_2(u)$.
  \item Dividing the $h \to 0^+$ limit of~\eqref{eq:discrete-schur-sandwich} by $t^2$ and sending $t \to 0$ recovers $\lim_{t \to 0} t^{-2}\allowbreak \min_{w \in W_0} g_A(\theta_0 + tu)\allowbreak[w + v, w + v] = B_0(q_\perp(v),\allowbreak q_\perp(v))$ (trivially for $v = 0$ when $r_2(u) = 0$).
\end{enumerate}
\end{corollary}

\begin{example}[Finite-$h$ Metric Birth Across a $\JMk{3}$ Kink]
\label{ex:ch4-relu-kink-witness}
Theorem~\ref{thm:3-1c-discrete-multidim-birth} resolves piecewise-linear $\JMk{3}$ kinks ($\phi_+(z) = \max(z, 0)$) at finite $h > 0$ with zero $\delta_R \to 0$ collapse. On $\Phi(\theta_1, \theta_2) = \phi_+(\theta_1 \theta_2)$ at $\theta_0 = (0, 0)$ (where $\delta_R = 0$) with $B \equiv 1$, the identity $\phi_+(z) - \phi_+(-z) = z$ gives $D_h\Phi(0, 0)[v] = 0$ for all $v \in \mathbb{R}^2$, $\mathcal{Q}_{t,h}(e_1, e_2) = \frac{1}{2}$, and $g_{A,h}(t, 0)[e_2, e_2] = \frac{t^2}{4}$ (with $g_{A,h}^{\mathrm{dir}}(t, 0)[(1, 1), (1, 1)] \ge \frac{t^2}{4}$) for every $t \neq 0$ and $h > 0$. Similarly, on a dormant $\JMk{3}$ neuron $\Phi(a, w) = a\,\phi_+(w x)$ at $(0, 0)$, stepping along $u = e_a$ keeps $\theta_t = (t, 0)$ on the kink $w = 0$ yet gives $\mathcal{Q}_{t,h}(e_a, e_w) = \frac{x}{2}$ and $g_{A,h}(t, 0)[e_w, e_w] = \frac{x^2}{4} t^2$ globally. For $x \neq 0$, a diagonal step across $|t x| < h |x|$ yields $D_h\Phi(t, t)[e_w] = t x\,\bar{S}_{\mathrm{sym},\phi_+,h|x|}(t x)$, where $\bar{S}_{\mathrm{sym},\sigma,h}(z) := (\sigma(z + h) - \sigma(z - h))/(2h)$, matching the switching Carry band of Proposition~\ref{thm:5-4-kink}.
\end{example}

\begin{remark}[Forward Stencil, Basis Dependence, and Open Activation Cones]
\label{rem:ch4-relu-open-cone}
Replacing centered $D_h$ by forward $D_h^+\Phi(\theta)[v] := h^{-1}\delta_{hv}\Phi(\theta)$ gives $\mathcal{Q}_{t,h}^+(u, v) = \frac{1}{th}\delta^2_{tu, hv}\Phi(\theta_0)$, while Proposition~\ref{prop:3-1a-discrete-awakening-schur}, Theorem~\ref{thm:3-1c-discrete-multidim-birth}, and Proposition~\ref{prop:3-1d-finite-h-cramer} hold verbatim. Unlike $D_h$, $D_h^+$ breaks oddness and two-sided symmetry: on $\phi_+(\theta_1\theta_2)$ at $(0, 0)$, $\mathcal{Q}_{t,h}^+(e_1, e_2) = 1$ for $t > 0$, $0$ for $t < 0$, and $D_h^+\Phi(0, 0)[e_1 + e_2] = h$. Across a kink at fixed $h > 0$, $J_h^{\mathcal{B}}(\theta)$ (or $J_h^{+,\mathcal{B}}(\theta)$) and $\operatorname{rank} g_{A,h}^{\mathcal{B}}(\theta)$ are frame-indexed rather than invariant under holding $\mathcal{B}$ fixed during a rotation: writing $\theta = Q\tilde{\theta}$ for the $45^\circ$ rotation ($\det Q = +1$) with $Q\tilde{e}_1 = e_- = (e_a - e_w)/\sqrt{2}$ and $Q\tilde{e}_2 = e_+ = (e_a + e_w)/\sqrt{2}$ on $\Phi(a, w) = a\,\phi_+(w)$, keeping the stencil frame \emph{unrotated} as $\tilde{\mathcal{B}} = (\tilde{e}_1, \tilde{e}_2)$ on $\Phi \circ Q$ probes along $e_\pm$ and gives $D_h\Phi(0, 0)[e_\pm] = h/4$ ($\operatorname{rank} J_h^{\tilde{\mathcal{B}}}(\Phi \circ Q)(0) = 1$; under $D_h^+$, $D_h^+\Phi(0, 0)[e_+] = h/2$ and $D_h^+\Phi(0, 0)[e_-] = 0$), whereas the original coordinate frame $\mathcal{B} = (e_a, e_w)$ gives $J_h^{\mathcal{B}}\Phi(0) = J_h^{+,\mathcal{B}}\Phi(0) = 0$. This illustrates \emph{fixed-axis chamber sensitivity} when $\mathcal{B}$ is not co-rotated; pulling the frame back covariantly via $\tilde{\mathcal{B}} = Q^\top\mathcal{B}$ instead recovers $J_h^{Q^\top\mathcal{B}}(\Phi \circ Q)(0) = J_h^{\mathcal{B}}\Phi(0) \circ Q = 0$ (and $J_h^{+,Q^\top\mathcal{B}}(\Phi \circ Q)(0) = 0$) identically at fixed $h > 0$. Basis independence returns in the Principle~2 $h \to 0^+$ limit of Corollary~\ref{cor:3-1e-smooth-slice-recovery}, which also agrees directly with one-sided smooth pullbacks on open regular activation cones $\mathcal{K}$ anchored at $\theta_0$.
\end{remark}

Theorem~\ref{thm:3-1c-discrete-multidim-birth} and Corollaries~\ref{cor:3-1c-isotropic-frame}--\ref{cor:3-1e-smooth-slice-recovery} complete the bridge between Section~\ref{sec:filtration-invariance}'s static filtration and finite-scale metric dynamics. Taking the discrete Schur complement over $W_0$ strips away tangential rotation and isolates the cokernel birth vector $q_{\perp, t, h}(v)$ (smoothly $q_\perp(v)$). Every linearly independent column of $\mathrm{II}_{u, t, h}$ (or $\mathrm{II}_u$) therefore creates a new positive-definite metric dimension. Once a finite-stencil step lifts a singular stratum into positive-definite Gram rank, Part~III's open-cone Ratchet cocycle (Chapters~\ref{sec:ratchet-flow-semigroup} and~\ref{sec:hyperbolic-coupled-chapter}) propagates that rank-nondegenerate Gram bundle across depth and time.

\paragraph{Bibliographical notes.}
Stratifications of singular map germs by intrinsic corank filtrations originate with Thom \cite{doi:10.1090/S0002-9904-1969-12138-5}, Boardman's singular jet submanifolds $\Sigma^I$ \cite{boardman-1967}, Porteous's intrinsic second derivative \cite{porteous1971}, and the classification of map singularities by Arnold, Gusein-Zade, and Varchenko \cite{arnold1985singularities}. In statistical learning theory, singular Fisher plateaus from redundant hidden units were pioneered by Fukumizu and Amari \cite{fukumizu-amari-2000,amari-park-ozeki-2006,wei-zhang-cousseau-ohta-amari-2008} and analyzed asymptotically for Bayesian posteriors by Watanabe \cite{watanabe2009algebraic,arXiv:1208.6338}, while positive-homogeneity layer rescaling symmetries were highlighted by Dinh, Pascanu, Bengio, and Bengio \cite{arXiv:1703.04933}. Training at the $2/\eta$ stability threshold was documented as the Edge of Stability by Cohen, Kaur, Li, Kolter, and Talwalkar \cite{arXiv:2103.00065}; Theorem~\ref{thm:3-2-coupling} provides an exact finite-step jet-bundle counterpart to cubic self-stabilization analyses \cite{arXiv:2209.15594,arXiv:2205.09745} and implicit gradient regularization \cite{arXiv:2009.11162}, while Theorems~\ref{thm:filtration-tb} and~\ref{thm:3-1c-discrete-multidim-birth} separate active feature-birthing fibers ($K_1 \setminus K_2$) from gauge-inert strata ($K_2^{\mathrm{str}}$) and connect finite-scale metric rank emergence directly to Porteous's cokernel second derivative. Having established the discrete jet arena and metric-birth geometry in Part~I, Part~II (Chapters~\ref{sec:ch1}--\ref{sec:data-scaling}) constructs the two-dimensional harmonic analysis pairing parameter-stage wavelets against intrinsic data Laplacians.

%% file: chapters/ch06_dual_plancherel/index.tex
\section{Dual Plancherel Frames}
\label{sec:ch1}

Part~I (Chapters~\ref{sec:jet-algebra}--\ref{sec:singular-filtration}) mapped the parameter-side singular jet filtration on $\ker D\Phi$ and metric birth across jet-mother nonlinearities $\sigma \in \JM$. Yet a neural network is neither a purely parameter-space dynamical system nor a purely data-space function estimator: it is a nonlinear coupling between two structurally asymmetric Hilbert spaces that share no common symmetry group and no direct inner product. On the parameter side, redundant parallel unit fibers inside $E = \mathbb{R}^P$ carry no general translation group linking interchangeable copies and hence no classical Fourier basis; their native algebraic structure is a nested flag of discrete unit-permutation fixed-point subspaces~\textup{(\textbf{M1})}. On the data side, $(\mathcal{X}_N, p)$ possesses no unit permutations; its native geometric structure is the spectral decomposition of an observer-side, label-free weighted data Laplacian $L_U$~\textup{(\textbf{T1})}.

Studying either space in isolation misses the central mechanism of multilayer feature learning. Parameter-only norms cannot tell whether a macroscopic weight update fits coherent semantic structure across a valley or memorizes erratic sample-level noise. Conversely, data-only spectral analyses cannot tell whether a high-frequency oscillation in $f_\theta(x)$ is being synthesized benignly by a coarse symmetric unit block or driven dangerously by individualized symmetry-broken coordinates. The bridge joining both spaces is the per-sample loss gradient $g_\theta(x) := \nabla_\theta\ell(\theta; x, y) \in E$, viewed as an $E$-valued cotangent field over $\mathcal{X}_N$, together with its finite input--parameter difference secants across sample edges---the Cross-Hessian (recovering $M(x, \theta) = D_x g_\theta(x)$ on smooth Principle~2 slices, while remaining defined on kinked $\JMk{3}$ networks without pointwise differentiability).

This chapter constructs the joint two-axis harmonic transform on $L^2(\mathcal{X}_N, p; E)$ in three steps. Section~\ref{sec:ch1-setup} defines the parameter-side Kronecker band projectors $\Pi_s$ and data-side weighted shells $\mathcal{Q}_r$, showing why difference projections and measure-weighted orthogonality are indispensable. Section~\ref{sec:ch1-plancherel} proves the exact two-dimensional Dual Plancherel identity and the Symmetry Selection Rule (Theorems~\ref{thm:1-1}--\ref{thm:1-2}). Finally, Section~\ref{sec:ch1-lp} introduces the sample-graph Dirichlet form $\mathrm{Dir}_U$ and establishes a dimension-free, two-sided Littlewood--Paley frame equivalence on every joint spectrogram cell $(s, r)$ (Theorem~\ref{thm:1-3}). Crucially, just as Fourier modes decompose an asymmetric waveform without requiring the waveform itself to be periodic, the orthogonal band projectors $\Pi_0, \dots, \Pi_K$ split \emph{every} parameter and gradient vector---including unstructured random initializations without exact weight ties---into its block-coherent mean ($\Pi_0$) and zero-sum dispersion bands ($\Pi_{s \ge 1}$), supplying the intrinsic Hilbert coordinates for mean elevation under Ratchet Flow (Section~\ref{sec:intro-four-act}) ahead of discrete-jet stage splitting (Chapter~\ref{sec:ch2}).

\begin{example}[Running Example (Part~II): Four-Point Valley and $D_{\mathrm{Lap}}$]
\label{ex:part2-four-point-dlap}
Continuing the running compass from Section~\ref{sec:intro-jet} and Example~\ref{ex:part1-kronecker-carry}, duplicate the twin-unit block~\eqref{eq:intro-concrete-block} once more into the $m = 4$ Kronecker--Haar hierarchy $(\Pi_0, \Pi_1, \Pi_2)$ of Remark~\ref{rem:ch1-concrete-kronecker}---contrasting function-preserving $(1, 1/k)$ copying (exact for all $\sigma \in \JM$) against isometric $(1/\sqrt{k}, 1/\sqrt{k})$ rescaling (norm- and function-preserving only on positively $1$-homogeneous $\JMk{3}$ cones, not bounded $\JMk{2}$ profiles)---and pair it with a four-point data graph $\{1, 2, 3, 4\}$ under uniform weights $p = (\tfrac{1}{4}, \tfrac{1}{4}, \tfrac{1}{4}, \tfrac{1}{4})$, forming two class valleys $\{1, 2\}$ and $\{3, 4\}$. Assign within-valley edges $(1, 2)$ and $(3, 4)$ weight $1$, weak cross-valley bridges $(2, 3)$ and $(1, 4)$ weight $\epsilon = 0.1$, and zero weight to $(1, 3)$ and $(2, 4)$. Every vertex has degree $1 + \epsilon = 1.1$, giving the combinatorial Laplacian $L_W$ (and the Chapter~\ref{sec:ch1} random-walk generator $L_U = 4 L_W$):
\[
  L_W \;=\;
  \begin{pmatrix}
    1+\epsilon & -1 & 0 & -\epsilon \\
    -1 & 1+\epsilon & -\epsilon & 0 \\
    0 & -\epsilon & 1+\epsilon & -1 \\
    -\epsilon & 0 & -1 & 1+\epsilon
  \end{pmatrix}.
\]
Direct multiplication verifies the orthogonal eigenbasis of $L_W$: $v_0 = (1,1,1,1)^\top$ ($\lambda_0 = 0$), $v_1 = (1,1,-1,-1)^\top$ ($\lambda_1 = 2\epsilon = 0.2$), $v_2 = (1,-1,-1,1)^\top$ ($\lambda_2 = 2$), and $v_3 = (1,-1,1,-1)^\top$ ($\lambda_{\max} = 2 + 2\epsilon = 2.2$). For any zero-mean label vector $y$ ($\bar{y} = 0$), the factor of $4$ cancels between $L_U = 4 L_W$ and $p_i = \tfrac{1}{4}$ ($\mathrm{Dir}_U(y) = \langle y, L_W y\rangle$ and $\mathrm{Var}_p(y) = \tfrac{1}{4}\|y\|_2^2$), so the normalized Dirichlet complexity index equals
\[
  D_{\mathrm{Lap}}(y)
  \;=\; \frac{\langle y, L_W y\rangle}{\lambda_{\max}(L_W)\,\|y - \bar{y}\mathbf{1}\|_2^2}
  \;=\; \frac{\mathrm{Dir}_U(y)}{\lambda_{\max}(L_U)\,\mathrm{Var}_p(y)}.
\]
\begin{enumerate}[label=\textup{(\arabic*)},leftmargin=2em,itemsep=2pt]
  \item \emph{Natural vs.\ shuffled labels.}
  For valley-aligned labels $y_{\mathrm{nat}} = v_1 = (1,1,-1,-1)^\top$, $\langle y_{\mathrm{nat}}, L_W y_{\mathrm{nat}}\rangle = 8\epsilon = 0.8$ and $\|y_{\mathrm{nat}}\|_2^2 = 4$, giving $D_{\mathrm{Lap}}(y_{\mathrm{nat}}) = \tfrac{0.2}{2.2} = \tfrac{1}{11} \approx 0.091 \ll 1$. For checkerboard shuffled labels $y_{\mathrm{shuf}} = v_3 = (1,-1,1,-1)^\top$, $\langle y_{\mathrm{shuf}}, L_W y_{\mathrm{shuf}}\rangle = 8 + 8\epsilon = 8.8$, giving $D_{\mathrm{Lap}}(y_{\mathrm{shuf}}) = \tfrac{2.2}{2.2} = 1$.
  \item \emph{Third-order $\JMk{3}$ ramp wavelet tail silencing.}
  On the activation side, the unit-step $\JMk{3}$ stencil
  \begin{align*}
    \Delta_1^{(3)}\phi_+(z)
    &\;=\; \phi_+(z + 3) - 3\,\phi_+(z + 2) \\
    &\qquad +\; 3\,\phi_+(z + 1) - \phi_+(z)
  \end{align*}
  evaluates to $\Delta_1^{(3)}\phi_+(-2) = +1$ and $\Delta_1^{(3)}\phi_+(-1) = -1$ at the kink, while vanishing identically for all $z \ge 0$ (all four arguments nonnegative, canceling as an affine combination) and all $z \le -3$ (all four terms zero).
\end{enumerate}
\end{example}

\input{chapters/ch06_dual_plancherel/s01_kronecker_laplacian_resolution}
\input{chapters/ch06_dual_plancherel/s02_dual_plancherel_identity}
\input{chapters/ch06_dual_plancherel/s03_littlewood_paley_tight_frames}

%% file: chapters/ch06_dual_plancherel/s01_kronecker_laplacian_resolution.tex
\subsection{Kronecker--Laplacian Resolution}
\label{sec:ch1-setup}

Two naive ways of decomposing parameter and sample spaces fail before a single theorem can be stated:
\begin{enumerate}[label=\textup{(\roman*)},leftmargin=2.2em,itemsep=3pt]
  \item \emph{Cumulative symmetry projections double-count coarse energy.} On redundant unit fibers~\textup{(\textbf{M1})}, symmetry breaking reverses the inclusion order between permutation groups and fixed-point subspaces: a larger permutation group $S_{\pi_{s-1}} \supseteq S_{\pi_s}$ enforces more equalities across parallel units and therefore carves out a \emph{smaller} fixed-point subspace $U_{s-1} \le U_s$. Projecting directly onto the cumulative subspaces $U_s$ overlaps coarse symmetric energy inside every finer stage. Only the orthogonal difference projectors $\Pi_s = P_{U_s} - P_{U_{s-1}}$ isolate pure stage-$s$ antisymmetric innovation.
  \item \emph{Unweighted sample matrices leak energy across imbalanced measures.} Whenever sample weights $p = (p_1, \dots, p_N)$ are non-uniform---under class imbalance, importance weighting, or quadrature of a non-uniform data density---Euclidean matrix orthogonality $\mathcal{Q}_r^\top \mathcal{Q}_{r'} = 0$ breaks self-adjointness in the empirical-risk inner product $L^2(p; E)$ and leaks batch-gradient energy across frequency shells. Orthogonality must be enforced with respect to $\mathrm{diag}(p)$, the exact measure governing the training objective, while keeping $\{\mathcal{Q}_r\}$ strictly on the observer side~\textup{(\textbf{T1})} rather than feeding $L_U$ to SGD.
\end{enumerate}

\begin{definition}[Dual Kronecker--Laplacian Frame and Joint Spectrogram]
\label{def:dual-plancherel-frame}
Let $(E, \langle \cdot, \cdot \rangle_E)$ be a finite-dimensional real Hilbert space, and let $\mathcal{X}_N = \{x_1, \dots, x_N\} \subset \mathbb{R}^{d_{\mathrm{in}}}$ carry weights $p_i \ge 0$.
\begin{enumerate}[label=\textup{(\arabic*)},leftmargin=2em,itemsep=4pt]
  \item \emph{Kronecker band projectors:} Given a nested filtration of closed subspaces
  \begin{equation}
  U_0 \;\le\; U_1 \;\le\; \dots \;\le\; U_{K-1} \;\le\; U_K \;=\; E
  \end{equation}
  with orthogonal projections $P_{U_s} : E \to U_s$, define $\Pi_s : E \to E$ by
  \begin{equation}
  \Pi_0 \;:=\; P_{U_0},
  \qquad
  \Pi_s \;:=\; P_{U_s} - P_{U_{s-1}} \quad (1 \le s \le K).
  \end{equation}
  \item \emph{$p$-orthogonal data shells:} For fields $f, g : \mathcal{X}_N \to E$, set
  \begin{equation}
  \langle f, g \rangle_{L^2(p; E)} \;:=\; \sum_{i=1}^N p_i\,\langle f_i, g_i \rangle_E,
  \qquad
  \|g\|_{L^2(p; E)}^2 \;:=\; \sum_{i=1}^N p_i\,\|g_i\|_E^2.
  \end{equation}
  A family $\{\mathcal{Q}_r\}_{r=0}^R \subset \mathbb{R}^{N \times N}$ is \emph{$p$-orthogonal} if
  \begin{equation}
  \sum_{r=0}^R \mathcal{Q}_r \;=\; I_N,
  \qquad
  \mathcal{Q}_r^\top\,\mathrm{diag}(p)\,\mathcal{Q}_{r'} \;=\; 0 \quad (r \neq r'),
  \end{equation}
  acting componentwise via $(\mathcal{Q}_r g)_i := \sum_{j=1}^N (\mathcal{Q}_r)_{ij}\,g(x_j)$.
  \item \emph{Joint cell and spectrogram energy:} For $g : \mathcal{X}_N \to E$, define
  \begin{align}
  g_{s, r}(x_i) &\;:=\; \Pi_s\bigl((\mathcal{Q}_r g)_i\bigr), \nonumber\\
  E_{s, r}(g) &\;:=\; \|g_{s, r}\|_{L^2(p; E)}^2 \;=\; \sum_{i=1}^N p_i\,\bigl\|\Pi_s\bigl((\mathcal{Q}_r g)_i\bigr)\bigr\|_E^2.
  \end{align}
\end{enumerate}
\end{definition}

Concretely, $E = \mathbb{R}^P$, probability normalization sets $\sum_{i=1}^N p_i = 1$, and $\langle \cdot, \cdot \rangle_{L^2(p; E)}$ is a semi-inner product (an inner product when every $p_i > 0$, or on $\mathrm{supp}(p)$). On redundant fibers, the filtration is realized by fixed-point subspaces $U_s = \mathrm{Fix}(S_{\pi_s})$ for a subgroup chain $S_{\pi_0} \supseteq S_{\pi_1} \supseteq \dots \supseteq S_{\pi_K} = \{\mathrm{id}\}$. In Definition~\ref{def:dual-plancherel-frame}(1), projection absorption ($P_{U_{s-1}} P_{U_s} = P_{U_{s-1}}$ for $U_{s-1} \le U_s$) guarantees $\Pi_s \Pi_{s'} = \delta_{s, s'}\Pi_s$ and $\sum_{s=0}^K \Pi_s = I_E$ identically, with $\mathrm{ran}(\Pi_0) = U_0$ and $\mathrm{ran}(\Pi_s) = U_s \cap U_{s-1}^\perp$ ($1 \le s \le K$): stage $s = 0$ ties every unit within a redundant fiber into a single global copy, while each higher band consists strictly of zero-sum antisymmetric splits breaking $S_{\pi_{s-1}}$ while preserving $S_{\pi_s}$. In Definition~\ref{def:dual-plancherel-frame}(2), completeness $\sum_{r=0}^R \mathcal{Q}_r = I_N$ and $L^2(p)$-orthogonality automatically imply idempotence on the support of $p$: writing $P := \mathrm{diag}(p)$, summing over $r'$ gives $P\mathcal{Q}_r = \mathcal{Q}_r^\top P\mathcal{Q}_r = \mathcal{Q}_r^\top P$ and hence $P(\mathcal{Q}_r^2 - \mathcal{Q}_r) = 0$, so $\mathcal{Q}_r^2 = \mathcal{Q}_r$ whenever every $p_i > 0$, while Theorems~\ref{thm:1-1}--\ref{thm:1-3} require only $p_i \ge 0$.

On the $(K+1) \times (R+1)$ grid $\{E_{s, r}(g)\}$, the four corners carry transparent physical meanings: cell $(0, 0)$ is the coarsest symmetric DC mean gradient; cell $(0, R)$ measures rapid sample-to-sample data oscillations perceived through tied symmetric units; cell $(K, 0)$ tracks fully symmetry-broken parameter drift driven by global DC bias; and cell $(K, R)$ is the pure memorization corner, where individualized parameters chase fine sample-level residuals. Tracking how gradient and Cross-Hessian energy migrate across this $(s, r)$ grid organizes the remainder of the monograph.

\begin{remark}
\label{rem:ch1-concrete-kronecker}
Consider a minimal $2$-layer block with $m = 4$ hidden units, parameter vector $\theta = (w_1, w_2, w_3, w_4;\allowbreak\, a_1, a_2, a_3, a_4) \in E = (\mathbb{R}^d)^4 \times \mathbb{R}^4$, and output $f_\theta(x) = \sum_{j=1}^4 a_j \sigma(\langle w_j, x\rangle)$. Choosing the dyadic subgroup chain $S_{\pi_0} = S_4 \supseteq S_{\pi_1} = S_{\{1,2\}} \times S_{\{3,4\}} \supseteq S_{\pi_2} = \{\mathrm{id}\}$ yields:
\leavevmode
\begin{itemize}[leftmargin=2em,itemsep=2pt]
  \item \emph{Stage $0$ ($U_0 = \mathrm{Fix}(S_4)$):} All four units match the global mean $(\bar{w}, \bar{a}) = \frac{1}{4}\sum_{j=1}^4 (w_j, a_j)$, giving the $1$-copy symmetric mode $\Pi_0\theta = (\bar{w},\bar{w},\bar{w},\bar{w};\, \bar{a},\bar{a},\bar{a},\bar{a})$.
  \item \emph{Stage $1$ ($U_1 = \mathrm{Fix}(S_{\{1,2\}} \times S_{\{3,4\}})$):} With pair means $(\bar{w}_A, \bar{a}_A)$ on $\{1,2\}$ and $(\bar{w}_B, \bar{a}_B)$ on $\{3,4\}$, setting $\delta_1 = \frac{1}{2}(\bar{w}_A - \bar{w}_B)$ and $\alpha_1 = \frac{1}{2}(\bar{a}_A - \bar{a}_B)$ gives the coarse block dipole $\Pi_1\theta = (+\delta_1,+\delta_1,-\delta_1,-\delta_1;\, +\alpha_1,+\alpha_1,-\alpha_1,-\alpha_1)$.
  \item \emph{Stage $2$ ($U_2 = E$):} Within-pair half-differences $\delta_{2A} = \frac{1}{2}(w_1 - w_2)$, $\delta_{2B} = \frac{1}{2}(w_3 - w_4)$ (and $\alpha_{2A}, \alpha_{2B}$) form $\Pi_2\theta = (+\delta_{2A},-\delta_{2A},+\delta_{2B},-\delta_{2B};\, +\alpha_{2A},-\alpha_{2A},+\alpha_{2B},-\alpha_{2B})$.
\end{itemize}
Direct inner products confirm $\langle \Pi_s \theta, \Pi_{s'} \theta \rangle_E = 0$ ($s \neq s'$) and $\|\theta\|_E^2 = \sum_{s=0}^2 \|\Pi_s\theta\|_E^2$; at general dyadic width $m = 2^K$, iterated pair permutations yield an orthogonal Haar-like tree resolution of $E$ indexed by symmetry-breaking depth $s \in \{0, \dots, K\}$. When embedding a single-unit predictor $v_{\mathrm{out}}\sigma(\langle \bar{w}, x\rangle)$ into a $k$-unit redundant fiber~\textup{(\textbf{M1})}, the choice of normalization separates two distinct activation regimes. The \emph{function-preserving $(1, 1/k)$ copy embedding} $(w_j, a_j) = (\bar{w}, v_{\mathrm{out}}/k)$ leaves the represented function $f_\theta$ unchanged across all jet-mother classes $\sigma \in \JM$---spanning both bounded-step $\JMk{2}$ profiles and unbounded $\JMk{3}$ ramps---at the price of scaling incoming and outgoing Euclidean norms asymmetrically to $\sqrt{k}\|\bar{w}\|$ and $\|v_{\mathrm{out}}\|/\sqrt{k}$. By contrast, the \emph{isometric $(1/\sqrt{k}, 1/\sqrt{k})$ rescaling} $(w_j, a_j) = (\bar{w}/\sqrt{k}, v_{\mathrm{out}}/\sqrt{k})$ preserves both Euclidean parameter norm and $f_\theta$ only on positively $1$-homogeneous $\JMk{3}$ cones, whereas on $\JMk{2}$ it rescales pre-activations inside $\sigma$ and alters the predictor itself.
\end{remark}

%% file: chapters/ch06_dual_plancherel/s02_dual_plancherel_identity.tex
\subsection{Dual Plancherel Identity}
\label{sec:ch1-plancherel}

Why can parameter-symmetry filtering and data-frequency filtering be applied simultaneously without an uncertainty clash between the two axes? Because $\Pi_s$ acts solely on parameter vectors inside $E$ whereas $\mathcal{Q}_r$ acts solely across sample indices $\{1, \dots, N\}$, the two operators act on opposite tensor factors of $L^2(p; E) \cong L^2(\mathcal{X}_N, p) \otimes E$. They therefore commute identically and decompose both per-sample gradient fields $g(x_i) \in E$ and Cross-Hessian fields $M(x_i) \in E^{d_{\mathrm{in}}}$ with zero cross-terms.

\begin{theorem}[Dual Plancherel Identity]
\label{thm:1-1}
Under Definition~\ref{def:dual-plancherel-frame} (requiring only $p_i \ge 0$), every pair of fields $f, g : \mathcal{X}_N \to E$ satisfies:
\leavevmode
\begin{enumerate}[label=\textup{(\arabic*)},leftmargin=2em,itemsep=2pt]
  \item \emph{Operator commutation and exact reconstruction:} For every $i \in \{1, \dots, N\}$,
  \begin{equation}
  \Pi_s\bigl((\mathcal{Q}_r g)_i\bigr) \;=\; \bigl(\mathcal{Q}_r(\Pi_s \circ g)\bigr)_i,
  \qquad
  \sum_{s=0}^K \sum_{r=0}^R g_{s, r}(x_i) \;=\; g(x_i).
  \end{equation}
  \item \emph{Two-dimensional cell orthogonality:} $\langle f_{s, r},\, g_{s', r'} \rangle_{L^2(p; E)} = 0$ whenever $(s, r) \neq (s', r')$.
  \item \emph{Dual Plancherel energy conservation:} $\|g\|_{L^2(p; E)}^2 = \sum_{s=0}^K \sum_{r=0}^R E_{s, r}(g)$, and for any Cross-Hessian field $M : \mathcal{X}_N \to E^{d_{\mathrm{in}}}$,
  \begin{equation}
  \sum_{i=1}^N p_i\,\|M(x_i)\|_F^2 \;=\; \sum_{s=0}^K \sum_{r=0}^R \sum_{c=1}^{d_{\mathrm{in}}} E_{s, r}(M_{\bullet, c}).
  \end{equation}
\end{enumerate}
\end{theorem}

\begin{proof}[Proof sketch]
Linearity of $\Pi_s$ commutes with finite scalar sums $\sum_{j=1}^N (\mathcal{Q}_r)_{ij} g(x_j)$, and summing $\sum_s \Pi_s = I_E$ against $\sum_r \mathcal{Q}_r = I_N$ gives~(1). For~(2), when $r \neq r'$ expanding $\langle f_{s,r}, g_{s',r'} \rangle_{L^2(p;E)}$ factors through $\mathcal{Q}_r^\top \mathrm{diag}(p)\mathcal{Q}_{r'} = 0$; when $r = r'$ and $s \neq s'$, pointwise orthogonality $\langle \Pi_s u, \Pi_{s'} w \rangle_E = 0$ kills each sample summand. Expanding $\|g\|_{L^2(p;E)}^2 = \|\sum_{s,r} g_{s,r}\|_{L^2(p;E)}^2$ via~(2) (and summing over input columns $c = 1, \dots, d_{\mathrm{in}}$) yields~(3) (Appendix~\ref{app:ch1}).
\end{proof}

\begin{remark}
\label{rem:ch1-tensor-necessity}
Reading Theorem~\ref{thm:1-1} in tensor-product coordinates $L^2(\mathcal{X}_N, p) \otimes E$ shows why seemingly natural adaptive bases fail. In $L^2(\mathcal{X}_N, p) \otimes E$, data shells act on the left leg ($\mathcal{Q}_r \otimes I_E$) while Kronecker bands act on the right leg ($I_N \otimes \Pi_s$), giving $(I_N \otimes \Pi_s)(\mathcal{Q}_r \otimes I_E) = \mathcal{Q}_r \otimes \Pi_s$. If one replaces fixed Kronecker bands $\Pi_s$ by an input-dependent parameter basis---such as local singular vectors of the per-sample Jacobian $D_\theta f(\theta, x_i)$---the parameter projector varies with $x_i$, breaking right-leg locality and destroying commutation with $\mathcal{Q}_r$. Similarly, expanding in a time-varying empirical Hessian eigenbasis entangles sample correlations directly into the parameter basis, making architectural symmetry stages inseparable from data regularity. Keeping $\Pi_s$ purely architectural and $\mathcal{Q}_r$ purely label-free preserves exact energy conservation at every step; $K = 0$ recovers data-space Parseval decomposition, and $R = 0$ recovers Kronecker Pythagoras on $E$.
\end{remark}

\begin{remark}
\label{rem:ch1-worked-2x2}
On a minimal $2$-unit fiber $E = \mathbb{R}^2$ ($S_{\pi_0} = S_2$, $S_{\pi_1} = \{\mathrm{id}\}$) over $N = 2$ uniform samples $\{x_1, x_2\}$ ($p = (\frac{1}{2}, \frac{1}{2})$) with $2$-point graph Laplacian $L_U = \bigl(\begin{smallmatrix} 1 & -1 \\ -1 & 1 \end{smallmatrix}\bigr)$, the band and shell projectors coincide as $2 \times 2$ matrices:
\begin{equation*}
\Pi_0 \;=\; \mathcal{Q}_0 \;=\; \frac{1}{2}\begin{pmatrix} 1 & 1 \\ 1 & 1 \end{pmatrix},
\qquad
\Pi_1 \;=\; \mathcal{Q}_1 \;=\; \frac{1}{2}\begin{pmatrix} 1 & -1 \\ -1 & 1 \end{pmatrix}.
\end{equation*}
Writing $g(x_i) = (g_{i,1}, g_{i,2})$ ($i \in \{1, 2\}$), the four joint cells $g_{s, r}(x_i)$ isolate:
\leavevmode
\begin{itemize}[leftmargin=2em,itemsep=2pt]
  \item $g_{0, 0}(x_i) = \frac{1}{4}(g_{1,1} + g_{1,2} + g_{2,1} + g_{2,2})(1, 1)$ (global symmetric DC mean);
  \item $g_{0, 1}(x_i) = (-1)^{i-1}\frac{1}{4}\bigl((g_{1,1}+g_{1,2}) - (g_{2,1}+g_{2,2})\bigr)(1, 1)$ (symmetric data contrast across $x_1$ vs.\ $x_2$);
  \item $g_{1, 0}(x_i) = \frac{1}{4}\bigl((g_{1,1}-g_{1,2}) + (g_{2,1}-g_{2,2})\bigr)(1, -1)$ (symmetry-breaking DC drift);
  \item $g_{1, 1}(x_i) = (-1)^{i-1}\frac{1}{4}\bigl((g_{1,1}-g_{1,2}) - (g_{2,1}-g_{2,2})\bigr)(1, -1)$ (pure memorization cell pulling units oppositely on $x_1$ vs.\ $x_2$).
\end{itemize}
Summing the four $L^2(p; E)$ squared norms recovers $\frac{1}{2}(\|g(x_1)\|_2^2 + \|g(x_2)\|_2^2)$ identically. Whenever $\theta \in U_0$, permutation equivariance forces $g_{i,1} = g_{i,2}$ on both samples, annihilating $g_{1, 0}$ and $g_{1, 1}$ even when $g(x_1) \neq g(x_2)$.
\end{remark}

That exact vanishing in Remark~\ref{rem:ch1-worked-2x2} generalizes to an unconditional selection rule across all stages and data shells: whenever parameters sit on a coarse symmetric stratum $U_{s_0}$, unit-permutation equivariance traps every per-sample gradient inside $U_{s_0}$.

\begin{theorem}[Symmetry Selection Rule]
\label{thm:1-2}
Under Definition~\ref{def:dual-plancherel-frame}, if $g(x_i) \in U_{s_0}$ for all $i \in \{1, \dots, N\}$ at stage $s_0 \in \{0, \dots, K\}$, then for every higher parameter band $s > s_0$ and every data shell $r \in \{0, \dots, R\}$,
\begin{equation}
g_{s, r}(x_i) \;=\; 0 \quad (\forall\,i \in \{1, \dots, N\}),
\qquad
E_{s, r}(g) \;=\; 0.
\end{equation}
\end{theorem}

Theorem~\ref{thm:1-2} operates like a symmetry selection rule in harmonic analysis. Because $(\mathcal{Q}_r g)_i = \sum_{j=1}^N (\mathcal{Q}_r)_{ij} g(x_j)$ is a scalar linear combination of vectors inside the closed subspace $U_{s_0}$, data-shell filtering can never move a vector out of $U_{s_0}$---no matter how violently the labels oscillate at high data frequency $r$. Projecting afterward by $\Pi_s$ ($s > s_0$), whose range lies in $U_{s-1}^\perp \subseteq U_{s_0}^\perp$, annihilates the cell identically. Dynamically, exact symmetry $\theta \in U_{s_0}$ keeps all full- and mini-batch gradients inside $U_{s_0}$ to all orders: escaping $U_{s_0}$ requires a symmetry-breaking seed $\Pi_{>s_0}\theta_0 \neq 0$, to which first-order linearization around $U_{s_0}$ is blind and which negative second-order Part~B curvature amplifies across the singular fiber (Chapters~\ref{sec:jet-algebra} and~\ref{sec:ch2}).

%% file: chapters/ch06_dual_plancherel/s03_littlewood_paley_tight_frames.tex
\subsection{Littlewood--Paley Spectral Frames}
\label{sec:ch1-lp}

Theorem~\ref{thm:1-1} conserves total norm across $(s, r)$, yet algebraic norm conservation alone does not measure how rapidly a gradient field varies across neighboring inputs in $\mathcal{X}_N$. Why not simply relate gradient variance to input-space variation by a global Poincar\'e inequality $\mathrm{Var}_p(g) \le \lambda_1^{-1}\mathrm{Dir}_U(g)$? Because a global Poincar\'e bound is strictly \emph{one-sided} and governed entirely by the worst-case spectral gap $\lambda_1$: it cannot distinguish a smooth valley-wide mode of Dirichlet energy $\lambda_1\|g\|^2$ from a sample-level memorization spike of energy $\lambda_R\|g\|^2$ ($\lambda_R \gg \lambda_1$). Partitioning the spectrum of $L_U$ into localized shells $\mathcal{Q}_r$ upgrades that loose global ceiling into a two-sided Littlewood--Paley frame bracket on every individual cell $(s, r)$.

\begin{definition}[Sample-Graph Data Dirichlet Form]
\label{def:data-dirichlet-form}
Under Definition~\ref{def:dual-plancherel-frame}, let $L_U \in \mathbb{R}^{N \times N}$ be a label-free, $L^2(p)$-self-adjoint ($P L_U = L_U^\top P$, $P := \mathrm{diag}(p)$), $L^2(p)$-positive-semidefinite data Laplacian on $(\mathcal{X}_N, p)$.
\begin{enumerate}[label=\textup{(\arabic*)},leftmargin=2em,itemsep=4pt]
  \item For $h : \mathcal{X}_N \to E$, its \emph{sample-graph data Dirichlet energy} is
  \begin{equation}
  \mathrm{Dir}_U(h) \;:=\; \langle h, L_U h\rangle_{L^2(p; E)} \;=\; \sum_{i=1}^N p_i\,\Bigl\langle h_i,\, \sum_{j=1}^N (L_U)_{ij}\, h_j \Bigr\rangle_E.
  \end{equation}
  \item A shell $\mathcal{Q}_r$ carries \emph{spectral bracket} $[\lambda_{r, \mathrm{lo}}, \lambda_{r, \mathrm{hi}}]$ ($0 < \lambda_{r, \mathrm{lo}} \le \lambda_{r, \mathrm{hi}}$) with \emph{condition number} $\kappa_r := \lambda_{r, \mathrm{hi}} / \lambda_{r, \mathrm{lo}}$ if every $h : \mathcal{X}_N \to E$ satisfies
  \begin{equation}
  \lambda_{r, \mathrm{lo}}\,\|\mathcal{Q}_r h\|_{L^2(p; E)}^2 \;\le\; \mathrm{Dir}_U(\mathcal{Q}_r h) \;\le\; \lambda_{r, \mathrm{hi}}\,\|\mathcal{Q}_r h\|_{L^2(p; E)}^2.
  \end{equation}
\end{enumerate}
\end{definition}

Explicitly, $P L_U = L_U^\top P$ ensures $\langle f, L_U h\rangle_{L^2(p; E)} = \langle L_U f, h\rangle_{L^2(p; E)}$ for all $f, h : \mathcal{X}_N \to E$, positive semidefiniteness reads $\mathrm{Dir}_U(h) \ge 0$, and $\kappa_r \ge 1$. On any symmetric weighted sample graph over $(\mathcal{X}_N, p)$ with edge weights $w_{xy} = w_{yx} \ge 0$ and random-walk generator $(L_U h)_x = p_x^{-1}\sum_{y \in \mathcal{X}_N} w_{xy}(h_x - h_y)$ ($p_x > 0$), Definition~\ref{def:data-dirichlet-form}(1) evaluates directly to the finite-difference sum $\mathrm{Dir}_U(h) = \frac{1}{2}\sum_{x, y \in \mathcal{X}_N} w_{xy}\,\|h_x - h_y\|_E^2 \ge 0$ without continuum smoothness assumptions.
On a Principle~2 smooth reversible drift-diffusion slice $p(x) \propto e^{-U(x)}$ where $D_x g_\theta = M$, integration by parts identifies $\mathrm{Dir}_U(g)$ directly with the Cross-Hessian energy $\mathbb{E}_p[\|M\|_F^2]$.
Moreover, expanding $h$ in an orthonormal basis of $E = \mathbb{R}^P$ shows that the vector bracket in Definition~\ref{def:data-dirichlet-form}(2) holds automatically---with zero $P$-dependent constant inflation---whenever the scalar quadratic form of $L_U$ is bracketed by $[\lambda_{r, \mathrm{lo}}, \lambda_{r, \mathrm{hi}}]$ on $\mathrm{ran}(\mathcal{Q}_r)$.

\begin{theorem}[Littlewood--Paley Frame Equivalence]
\label{thm:1-3}
Under Definitions~\ref{def:dual-plancherel-frame} and~\ref{def:data-dirichlet-form}, suppose data shell $\mathcal{Q}_r$ carries the two-sided spectral bracket $0 < \lambda_{r, \mathrm{lo}} \le \lambda_{r, \mathrm{hi}}$. Then for every parameter band $s \in \{0, \dots, K\}$ and every field $g : \mathcal{X}_N \to E$,
\begin{equation}
\lambda_{r, \mathrm{hi}}^{-1}\,\mathrm{Dir}_U(g_{s, r}) \;\le\; E_{s, r}(g) \;\le\; \lambda_{r, \mathrm{lo}}^{-1}\,\mathrm{Dir}_U(g_{s, r}),
\end{equation}
with exact isometric equality $E_{s, r}(g) = \lambda_{r, \mathrm{lo}}^{-1}\mathrm{Dir}_U(g_{s, r})$ on monochromatic shells ($\lambda_{r, \mathrm{lo}} = \lambda_{r, \mathrm{hi}}$). Moreover, for any nontrivial band $\mathrm{ran}(\Pi_s) \neq \{0\}$, both frame constants $\lambda_{r, \mathrm{hi}}^{-1}$ and $\lambda_{r, \mathrm{lo}}^{-1}$ are unimprovable on any shell containing two $L^2(p)$-nonzero eigenmodes $\phi_{\mathrm{lo}}, \phi_{\mathrm{hi}} \in \mathrm{ran}(\mathcal{Q}_r)$ at $\lambda_{r, \mathrm{lo}}$ and $\lambda_{r, \mathrm{hi}}$ (understood in the quotient $L^2(p)$ sense $P L_U \phi = \lambda P \phi$, i.e.\ holding on $\mathrm{supp}(p)$ when some $p_i = 0$).
\end{theorem}

Three geometric features make Theorem~\ref{thm:1-3} a precision instrument across scales. First, frame distortion on shell~$r$ depends solely on the dimensionless bandwidth ratio $\kappa_r = \lambda_{r, \mathrm{hi}} / \lambda_{r, \mathrm{lo}}$: grouping eigenvalues into dyadic Littlewood--Paley octaves ($\kappa_r \le 2$) locks $E_{s, r}(g)$ and $\lambda_{r, \mathrm{lo}}^{-1}\mathrm{Dir}_U(g_{s, r})$ within a universal factor of~$2$ uniformly across all symmetry stages $s$, network depths $L$, and parameter counts $P$. Second, the strict positivity hypothesis $\lambda_{r, \mathrm{lo}} > 0$ enforces structural separation of the $r = 0$ DC atom ($\lambda_0 = 0$): shifting every per-sample gradient by a constant vector changes the batch mean while leaving cross-sample input--parameter difference secants and the Cross-Hessian (recovering $M(x_i) = D_x g_\theta(x_i)$ on smooth Principle~2 slices) identically unchanged ($\mathrm{Dir}_U(g_{s, 0}) = 0$). Third, writing $E_{s, r}(g) \asymp \lambda_r^{-1}\mathrm{Dir}_U(g_{s, r})$ across positive shells $r \ge 1$ exposes an intrinsic $1/\lambda_r$ spectral damping: per unit of cross-sample edge variation (or Cross-Hessian roughness), high-frequency shells ($r \gg 1$) suppress spectrogram energy by $1/\lambda_r$, whereas low-frequency valley shells ($r \approx 1$) amplify coherent input variation into dominant gradient energy.

\begin{figure}[ht]
\centering
\resizebox{0.82\textwidth}{!}{\input{figures/fig17_dual_plancherel_lp.tex}}
\caption{Dual Kronecker--Laplacian resolution (Chapter~\ref{sec:ch1}): \textbf{(a)}~commuting projectors $\mathcal{Q}_r \otimes \Pi_s$ isolating spectrogram cell $g_{s,r}$ (Definition~\ref{def:dual-plancherel-frame}, Theorem~\ref{thm:1-1}); \textbf{(b)}~$L_U$ spectrum separating the $r = 0$ DC atom from dyadic Littlewood--Paley octaves ($[\lambda_1, 2\lambda_1]$, $(2^{r-1}\lambda_1, 2^r\lambda_1]$) with $\kappa_r \le 2$ (Definition~\ref{def:data-dirichlet-form}, Theorem~\ref{thm:1-3}).}
\label{fig:dual-plancherel-lp}
\end{figure}
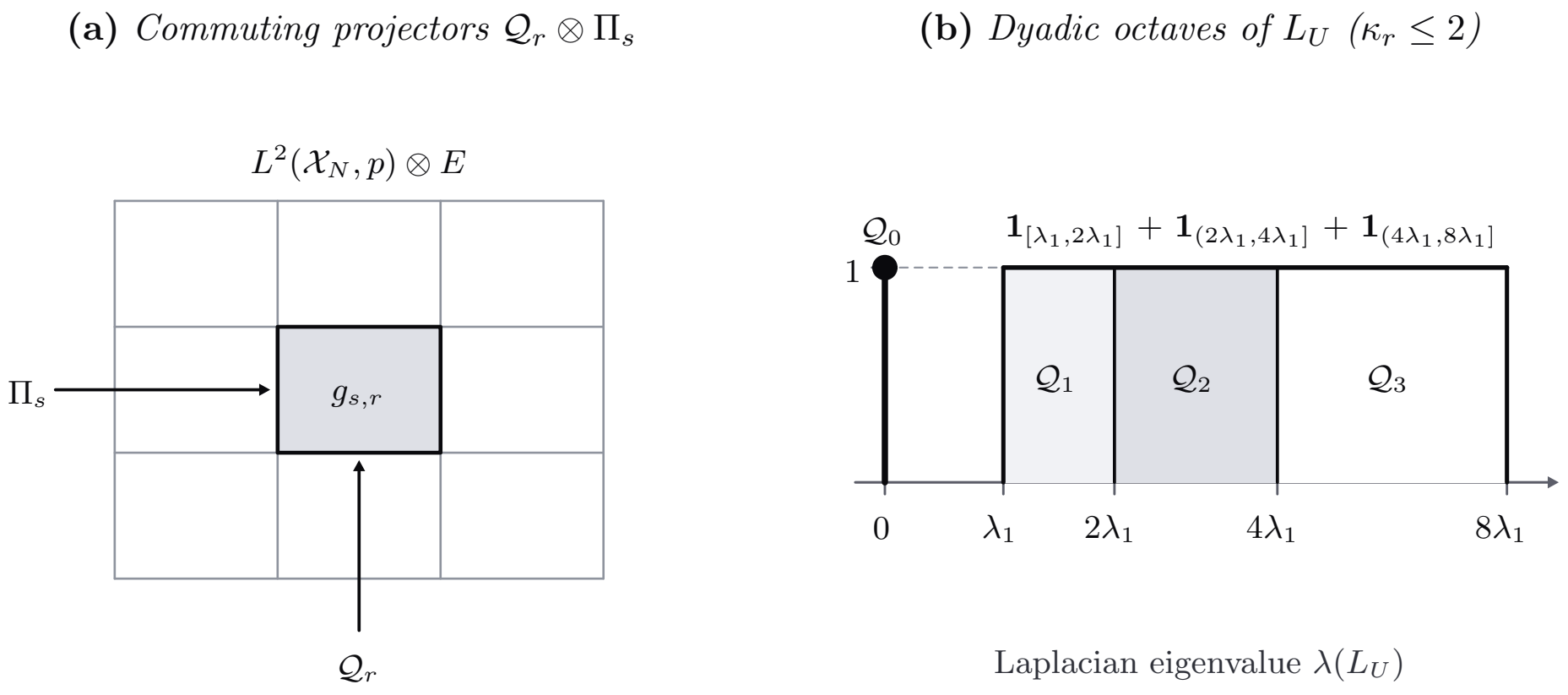

\begin{remark}
\label{rem:ch1-lp-saturation}
To verify unimprovability of both constants in Theorem~\ref{thm:1-3}, suppose $p_i > 0$ and $\mathcal{Q}_r$ contains two $p$-orthonormal eigenmodes $\phi_{\mathrm{lo}}, \phi_{\mathrm{hi}} \in L^2(\mathcal{X}_N, p)$ of $L^2(p)$-self-adjoint $L_U$ with eigenvalues $0 < \lambda_{r, \mathrm{lo}} < \lambda_{r, \mathrm{hi}}$. For any unit vector $e \in \mathrm{ran}(\Pi_s)$ and scalars $\alpha, \beta \in \mathbb{R}$, setting $g_{s, r}(x_i) := (\alpha \phi_{\mathrm{lo}}(x_i) + \beta \phi_{\mathrm{hi}}(x_i))\,e$ yields
\begin{equation*}
E_{s, r}(g) \;=\; \alpha^2 + \beta^2,
\qquad
\mathrm{Dir}_U(g_{s, r}) \;=\; \lambda_{r, \mathrm{lo}}\,\alpha^2 + \lambda_{r, \mathrm{hi}}\,\beta^2.
\end{equation*}
Choosing $\beta = 0$ hits the upper bound $E_{s, r}(g) = \lambda_{r, \mathrm{lo}}^{-1}\mathrm{Dir}_U(g_{s, r})$, while choosing $\alpha = 0$ hits the lower bound $E_{s, r}(g) = \lambda_{r, \mathrm{hi}}^{-1}\mathrm{Dir}_U(g_{s, r})$. Disjoint dyadic octaves ($[\lambda_1, 2\lambda_1]$ for $r = 1$ and $(2^{r-1}\lambda_1, 2^r\lambda_1]$ for $r \ge 2$) cover $[\lambda_1, \lambda_{\max}]$ (partitioning $[\lambda_1, 2^R\lambda_1]$ and hence the nonzero spectrum of $L_U$) without endpoint double-counting so $\sum_{r=0}^R \mathcal{Q}_r = I_N$, keeping $\kappa_r \le 2$ everywhere while requiring only $R = \max\bigl(1, \lceil\log_2(\lambda_{\max}/\lambda_1)\rceil\bigr)$ positive dyadic shells (plus the $r = 0$ DC shell; Figure~\ref{fig:dual-plancherel-lp}).
\end{remark}

\paragraph{Bibliographical notes.}
Orthogonal energy conservation and dyadic brackets originate with Plancherel \cite{plancherel1910contribution}, Littlewood--Paley \cite{littlewood1931theorems}, and Calder{\'o}n \cite{calderon1964intermediate}. Parameter-axis cluster selection builds on coupled-cell bifurcation theory \cite{doi:10.1007/978-1-4612-4574-2,doi:10.1137/S1111111103419896,doi:10.1017/S0305004107000345}; data-axis graph Laplacians on Chung \cite{chung1997spectral}, Belkin--Niyogi \cite{belkin-niyogi-2003}, and Coifman--Lafon \cite{doi:10.1016/j.acha.2006.04.006}. Theorems~\ref{thm:1-1}--\ref{thm:1-3} join both axes across the Cross-Hessian; Chapter~\ref{sec:ch2} next passes from cotangent fields to forward outputs $f_\theta$ synthesizing discrete-jet mother wavelets in $\JM$.

%% file: figures/fig17_dual_plancherel_lp.tex
\begingroup
\linespread{1.0}\selectfont\normalfont\normalsize
\setlength{\unitlength}{1pt}%
\setlength{\parindent}{0pt}%
\definecolor{ink}{rgb}{0.04,0.04,0.05}%
\definecolor{slate}{rgb}{0.18,0.19,0.22}%
\definecolor{muted}{rgb}{0.24,0.25,0.28}%
\providecommand{\partsc}[1]{}\renewcommand{\partsc}[1]{{\small\color{slate}P{\scriptsize\kern0.05em A\kern0.05em R\kern0.05em T}~#1}}%
\providecommand{\partch}[1]{}\renewcommand{\partch}[1]{{\scalebox{0.90}{\small\itshape\color{slate} #1}}}%
\providecommand{\partnm}[1]{}\renewcommand{\partnm}[1]{{\small\bfseries\color{ink} #1}}%
\providecommand{\ptitle}[2]{}\renewcommand{\ptitle}[2]{{\small\textbf{(#1)}\ \textit{#2}}}%
\providecommand{\flbl}[1]{}\renewcommand{\flbl}[1]{{\small #1}}%
\providecommand{\fbf}[1]{}\renewcommand{\fbf}[1]{{\small\bfseries #1}}%
\providecommand{\fit}[1]{}\renewcommand{\fit}[1]{{\scalebox{0.90}{\small\itshape\color{slate} #1}}}%
\providecommand{\axlbl}[1]{}\renewcommand{\axlbl}[1]{{\footnotesize\color{slate} #1}}%
\providecommand{\fsm}[1]{}\renewcommand{\fsm}[1]{{\footnotesize #1}}%
\providecommand{\fsmbf}[1]{}\renewcommand{\fsmbf}[1]{{\footnotesize\bfseries #1}}%
\vbox to 208.00bp{\hbox to 456.00bp{\color{ink}%
  \begin{picture}(456.00,208.00)(0,0)%
    \put(0,0){\includegraphics[width=456.00bp,height=208.00bp]{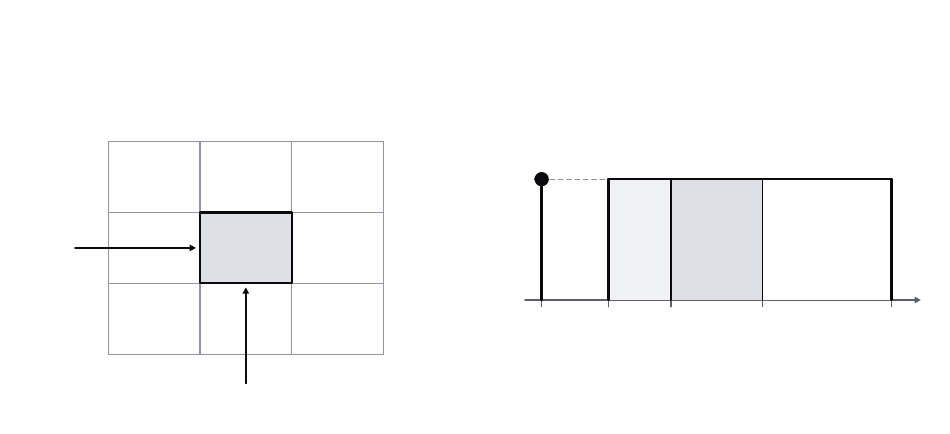}}%
    \put(11.00,184.00){\parbox{210.00bp}{\centering \ptitle{a}{Commuting projectors $\mathcal{Q}_r \otimes \Pi_s$}}}
    \put(96.00,84.50){\parbox{44.00bp}{\centering \fsmbf{$g_{s,r}$}}}
    \put(0.00,85.50){\parbox{34.00bp}{\raggedleft \fsm{$\Pi_s$}}}
    \put(100.00,11.00){\parbox{36.00bp}{\centering \fsm{$\mathcal{Q}_r$}}}
    \put(46.00,148.00){\parbox{144.00bp}{\centering \fsm{$L^2(\mathcal{X}_N, p) \otimes E$}}}
    \put(239.00,184.00){\parbox{214.00bp}{\centering \ptitle{b}{Dyadic octaves of $L_U$ ($\kappa_r \le 2$)}}}
    \put(241.00,129.50){\parbox{38.00bp}{\centering \fsmbf{$\mathcal{Q}_0$}}}
    \put(238.50,118.80){\parbox{16.00bp}{\raggedleft \fsm{$1$}}}
    \put(291.00,129.50){\parbox{138.00bp}{\centering \fsm{\textbf{1}$_{[\lambda_1,2\lambda_1]}$ + \textbf{1}$_{(2\lambda_1,4\lambda_1]}$ + \textbf{1}$_{(4\lambda_1,8\lambda_1]}$}}}
    \put(249.00,49.00){\parbox{22.00bp}{\centering \fsm{$0$}}}
    \put(279.00,49.00){\parbox{26.00bp}{\centering \fsm{$\lambda_1$}}}
    \put(307.00,49.00){\parbox{30.00bp}{\centering \fsm{$2\lambda_1$}}}
    \put(351.00,49.00){\parbox{30.00bp}{\centering \fsm{$4\lambda_1$}}}
    \put(413.00,49.00){\parbox{30.00bp}{\centering \fsm{$8\lambda_1$}}}
    \put(293.00,89.52){\parbox{28.00bp}{\centering \fsm{$\mathcal{Q}_1$}}}
    \put(330.00,89.52){\parbox{28.00bp}{\centering \fsm{$\mathcal{Q}_2$}}}
    \put(383.00,89.52){\parbox{28.00bp}{\centering \fsm{$\mathcal{Q}_3$}}}
    \put(261.00,12.00){\parbox{170.00bp}{\centering \axlbl{Laplacian eigenvalue $\lambda(L_U)$}}}%
  \end{picture}\hss}\vss}%
\endgroup

%% file: chapters/ch07_mother_wavelets/index.tex
\section{Jet Mother Wavelets}
\label{sec:ch2}

Taken in isolation, neither a saturating sigmoid such as $\tanh(z)$ nor a piecewise-linear ramp such as $\mathrm{ReLU}(z) = \max(z, 0)$ is localized in space: a single neuron $\sigma(\langle w, x \rangle + b)$ slices all of $\mathbb{R}^d$ with an unbounded ridge rather than a local bump, while classical aggregate norms---total parameter Frobenius norm $\|\theta\|_2$, layerwise spectral products, or top Gauss--Newton eigenvalues---are blind to whether energy \emph{inside} a redundant $k$-unit fiber~\textup{(\textbf{M1})} sits in a coherent Kronecker share ($v_j = v_{\mathrm{out}}/k$) or a sign-cancelling dipole ($+M, -M$). This chapter shows that spatial wavelet localization and fiber tension--frequency uncertainty emerge jointly whenever parallel units split apart from a shared centroid $\bar{w}$. Section~\ref{sec:ch2-wavelets} develops the $\JMk{q}$ and quasi-monotone $\JMk{q}^{\mathrm{qm}}(\varepsilon_{\mathrm{dip}})$ mother-wavelet mechanism (Axiom~\textup{(\textbf{M2})}, Definition~\ref{def:intro-jet-mother}, writing $q \ge 2$ for jet order so $k$ denotes fiber copy count), showing why unit-permutation symmetry on tied strata induces quartic $O(\|\Pi_s\theta\|_E^4)$ plateaus and evaluates universal forward-difference stencils $\Delta_h^{(q)}\sigma$ across $\tanh$, $\mathrm{ReLU}$, $\mathrm{SiLU}$, $\mathrm{GELU}$, and $\mathrm{Mish}$ (Proposition~\ref{rem:ch7-forward-diff-witnesses}). Section~\ref{sec:ch3-redundant-energy} then defines Redundancy Tension $\tau_k(a) = \frac{1}{k} + \Delta\tau_k(a)$ (Definition~\ref{def:redundancy-tension}), establishes the \textbf{[Unconditional Identity]} aligned-fiber shear-dilution law explaining why coherent updates amplify the mean readout $k$-fold while conserving centered variance $D$ in $T^{(2)}$ Carry to dilute $\Delta\tau \propto 1/\|v\|^2$ passively (Theorem~\ref{thm:3-5-redundant}), and proves the all-scale two-channel Lipschitz tension--split uncertainty bound governing high-frequency wavelet synthesis (Proposition~\ref{prop:ch8-tension-split-uncertainty}).

\input{chapters/ch07_mother_wavelets/s02_jet_mother_wavelets_concrete_witnesses}
\input{chapters/ch08_uncertainty/index}

%% file: chapters/ch07_mother_wavelets/s02_jet_mother_wavelets_concrete_witnesses.tex
\subsection{Mother-Wavelet Witnesses}
\label{sec:ch2-wavelets}

On a permutation-symmetric stratum $\theta_{\le s-1} \in U_{s-1}$ (Definition~\ref{def:dual-plancherel-frame}\textup{(1)}), unit-permutation invariance traps $\nabla_\theta f(\theta_{\le s-1}, x)$ inside $U_{s-1}$, so every zero-sum antisymmetric split $\Pi_s\theta \in U_{s-1}^\perp$ has vanishing first variation $\langle \nabla_\theta f(\theta_{\le s-1}, x), \Pi_s\theta\rangle_E = 0$ identically at every input $x$. Consequently, the stage-$s$ functional detail $\psi_s(\theta)(x) = f(\theta_{\le s}, x) - f(\theta_{\le s-1}, x)$ starts at second order in $\|\Pi_s\theta\|_E$ (quartic $O(\|\Pi_s\theta\|_E^4)$ squared truncation plateaus) while cancelling the Sum slot in $T^{(2)}$ (Definition~\ref{def:half-adder-group}) to engage the $q$-th forward finite-difference stencil $\Delta_h^{(q)}\sigma$ of~\eqref{eq:canonical-jm-stencil} ($\sigma \in \JMk{q}$). Because $\Delta_h^{(q)}$ annihilates all polynomials of degree $\le q - 1$, order-$q$ discrete jets act directly as intrinsic mother wavelets: second differences strip away the $\pm 1$ plateaus of bounded sigmoids in $\JMk{2}$ ($\Delta_h^{(2)}\tanh$) to leave exponentially localized biphasic waves, whereas three-branch second differences $(+1, -2, +1)$ on piecewise-linear ramps in $\JMk{3}$ ($\mathrm{ReLU}$) cancel linear growth outside a finite strip to synthesize compactly supported triangular hats. Proposition~\ref{rem:ch7-forward-diff-witnesses} and Table~\ref{tab:ch7-activation-witnesses} record explicit forward-difference witness parameters across strictly monotone ($\JMk{q}$) and quasi-monotone ($\JMk{q}^{\mathrm{qm}}(\varepsilon_{\mathrm{dip}})$) activations.

\begin{proposition}[Forward-Difference $\JMk{q}$ Activation Witnesses]
\label{rem:ch7-forward-diff-witnesses}
At any stencil scale $h > 0$, the standard activations below satisfy Definition~\ref{def:intro-jet-mother} with explicit parameters $(L_\sigma,\allowbreak S_{\mathrm{active}},\allowbreak \kappa_q,\allowbreak Z_{\mathrm{tail}},\allowbreak \varphi_{\mathrm{tail}})$ and scale-$h$ dip envelope $\varepsilon_{\mathrm{dip}}(h) \ge 0$ obeying $\Delta_h^{(1)}\sigma(z) \ge -\varepsilon_{\mathrm{dip}}(h)\,h$ for all $z \in \mathbb{R}$~\eqref{eq:canonical-jm-qm}:
\leavevmode
\begin{enumerate}[label=\textup{(\arabic*)},leftmargin=2em,itemsep=2pt]
  \item \emph{Hyperbolic tangent ($\tanh \in \JMk{2}$, $q = 2$):} $L_\sigma = 1$, $\varepsilon_{\mathrm{dip}} = 0$, active core $S_{\mathrm{active}} = \{-2h, 0\}$ with $\kappa_2 = \frac{2\tanh^3 h}{1 + \tanh^2 h} > 0$, and tail $|\Delta_h^{(2)}\tanh(z)| \le \varphi_{\mathrm{tail}}(|z|) := 8 h^2 e^{-2(|z| - 2h)}$ for $|z| \ge Z_{\mathrm{tail}} := 2h$.
  \item \emph{Rectified linear unit ($\mathrm{ReLU} \in \JMk{3}$, $q = 3$):} $L_\sigma = 1$, $\varepsilon_{\mathrm{dip}} = 0$, active core $S_{\mathrm{active}} = \{-2h, -h\}$ with $\kappa_3 = h > 0$, and compact tail $\Delta_h^{(3)}\mathrm{ReLU}(z) \equiv 0$ ($\varphi_{\mathrm{tail}} \equiv 0$) for $|z| \ge Z_{\mathrm{tail}} := 3h$.
  \item \emph{Quasi-monotone smooth ramps ($\mathrm{SiLU}, \mathrm{GELU}, \mathrm{Mish} \in \JMk{3}^{\mathrm{qm}}(\varepsilon_{\mathrm{dip}})$, $q = 3$):} Each splits as $\sigma(z) = \mathrm{ReLU}(z) + r(z)$ with exponentially or Gaussian-decaying $r(z)$, obeys $|\Delta_h^{(3)}\sigma(z)| \ge \kappa_3 > 0$ on $S_{\mathrm{active}} = \{-h\}$ for all $h > 0$, as well as on $\{-2h, -h\}$ for all $h > 0$ on $\mathrm{SiLU}/\mathrm{GELU}$ and $h \neq h_* \approx 0.17972$ on $\mathrm{Mish}$, satisfying the parameter bounds of Table~\ref{tab:ch7-activation-witnesses}.
\end{enumerate}
\end{proposition}

\begin{table}[ht]
\centering
\small
\setlength{\tabcolsep}{4pt}
\renewcommand{\arraystretch}{1.36}
\caption{Explicit $\JMk{q}$ and $\JMk{q}^{\mathrm{qm}}(\varepsilon_{\mathrm{dip}})$ witness parameters across activations at scale $h > 0$. Active cores $S_{\mathrm{active}}$, tail cutoffs $Z_{\mathrm{tail}}$, additive dips $\varepsilon_{\mathrm{dip}}^{\mathrm{add}}$, and $h = 1$ evaluations are given in the text below; uniform-in-$h$ slope ceilings ($\le 1.10, 0.10$, etc.) and the exact $\mathrm{erf}$-$\mathrm{GELU}$ Gaussian tail summarize Principle~2 smooth-slice bounds (Appendix~\ref{app:proofs}).}
\label{tab:ch7-activation-witnesses}
\begin{tabular}{@{}>{\raggedright\arraybackslash}p{0.20\textwidth}>{\raggedright\arraybackslash}p{0.09\textwidth}>{\raggedright\arraybackslash}p{0.10\textwidth}>{\raggedright\arraybackslash}p{0.28\textwidth}>{\raggedright\arraybackslash}p{0.24\textwidth}@{}}
\toprule
Activation ($q$) & $L_\sigma$ & $\varepsilon_{\mathrm{dip}}$ & Active Floor $\kappa_q$ & Tail $\varphi_{\mathrm{tail}}(r)$ \\
\midrule
$\tanh$ ($2$) & $1$ & $0$ & $\frac{2\tanh^3 h}{1+\tanh^2 h}$ & $8h^2 e^{-2(r-2h)}$ \\
\addlinespace[4pt]
$\mathrm{ReLU}$ ($3$) & $1$ & $0$ & $h$ & $0$ \\
\addlinespace[4pt]
$\mathrm{SiLU}$ ($3$) & $\le 1.10$ & $\le 0.10$ & $h\frac{2\tanh^3(h/2)}{1+\tanh^2(h/2)}$ & $8(r{-}3h)e^{-(r-3h)}$\newline {\footnotesize ($r \ge 3h + 1$)} \\
\addlinespace[4pt]
$\mathrm{GELU}$ ($3$) & $\le 1.13$ & $\le 0.13$ & $h\bigl(2\operatorname{erf}(\frac{h}{\sqrt{2}})-\operatorname{erf}(\sqrt{2}h)\bigr)$ & $\frac{8}{\sqrt{2\pi}}e^{-(r-3h)^2/2}$ \\
\addlinespace[4pt]
$\mathrm{GELU}_{\tanh}$ ($3, h{=}3$) & $\le 3$ & $\frac{7}{100}$ & $\frac{29}{10}$ & $8e^{-(r-9)/2}$ \\
\addlinespace[4pt]
$\mathrm{Mish}$ ($3$) & $\le 1.09$ & $\le 0.12$ & $-\Delta_h^{(3)}\sigma(-h)$ ($\{-h\}$) & $8(r{-}3h)e^{-(r-3h)}$\newline {\footnotesize ($r \ge 3h + 1$)} \\
\bottomrule
\end{tabular}
\end{table}

Proposition~\ref{rem:ch7-forward-diff-witnesses} holds across general stencil scales $h > 0$. Exact $\mathrm{erf}$-$\mathrm{GELU}$ uses Principle~2 continuous Gaussian-integral bounds in Appendix~\ref{app:proofs} (Remark~\ref{rem:ch7-principle2-erf-companion}), while for $\mathrm{GELU}_{\tanh}$, $\mathrm{SiLU}$, and $\mathrm{Mish}$ the representative macroscopic scale $h = 3$ further provides calculus-free rational and exponential evaluation witnesses (detailed below and in Table~\ref{tab:ch7-activation-witnesses}).

For $\tanh$, oddness annihilates the centered stencil at $z = -h$ ($\Delta_h^{(2)}\tanh(-h) \equiv 0$), while shifting by $\pm h$ gives $\Delta_h^{(2)}\tanh(-2h) = -\Delta_h^{(2)}\tanh(0) = 2\tanh(h) - \tanh(2h) = \kappa_2$. The exact hyperbolic difference identity $\Delta_h^{(2)}\tanh(z) = -2\sinh^2(h)\frac{\tanh(z + h)}{\cosh z\,\cosh(z + 2h)}$ with $0 < \sinh h = \frac{1}{2}e^h(1 - e^{-2h}) \le h e^h$ (via $1 - e^{-2h} \le 2h$) and $\cosh t \ge \frac{1}{2}e^{|t|}$ gives the explicit finite-cutoff tail envelope $\varphi_{\mathrm{tail}}(|z|)$ on $|z| \ge Z_{\mathrm{tail}} = 2h$ (evaluating to $\le \varepsilon_{\mathrm{cut}}$ at finite cutoff $Z_{\mathrm{cut}} = 2h + \frac{1}{2}\ln\max(1, 8h^2/\varepsilon_{\mathrm{cut}})$). For $\mathrm{ReLU}$, $\Delta_h^{(3)}\mathrm{ReLU}(-2h) = h$ and $\Delta_h^{(3)}\mathrm{ReLU}(-h) = -h$. All four stencil points are nonnegative for $z \ge 0$ (where $\Delta_h^{(3)}$ kills linear functions) and nonpositive for $z \le -3h$, certifying exact tail vanishing $\varphi_{\mathrm{tail}} \equiv 0$ on $|z| \ge Z_{\mathrm{tail}} = 3h$.

For the smooth non-monotone ramps $\mathrm{SiLU}(z) = z/(1 + e^{-z})$, exact $\mathrm{GELU}(z) = \frac{1}{2}z\bigl(1 + \operatorname{erf}(z/\sqrt{2})\bigr)$, and $\mathrm{Mish}(z) = z\tanh(\ln(1 + e^z))$, the additive-dip bound $\sigma(z + h) - \sigma(z) \ge -\varepsilon_{\mathrm{dip}}^{\mathrm{add}}$ gives $\varepsilon_{\mathrm{dip}}(h) \le \varepsilon_{\mathrm{dip}}^{\mathrm{add}}/h$ directly without derivatives (while Principle~2 smooth-slice slope bounds establish the uniform-in-$h$ ceilings of Table~\ref{tab:ch7-activation-witnesses}, yielding $\bar{S}_{\mathrm{sym},\sigma,h}(z) \ge -\varepsilon_{\mathrm{dip}}$). Their Lipschitz constants, uniform slope floors, additive dips, and tail cutoffs are: $\mathrm{SiLU}$ with $L_\sigma \approx 1.09984$, floor $-0.09984$, $\varepsilon_{\mathrm{dip}}^{\mathrm{add}} \le 0.28$, and $Z_{\mathrm{tail}} = 3h + 1$; exact $\mathrm{GELU}$ with $L_\sigma \approx 1.12890$, floor $-0.12890$, $\varepsilon_{\mathrm{dip}}^{\mathrm{add}} \approx 0.16997 \le 0.17$ (Appendix~\ref{app:proofs}), and $Z_{\mathrm{tail}} = 3h$; and $\mathrm{Mish}$ with $L_\sigma \approx 1.08850$, floor $-0.11253$, $\varepsilon_{\mathrm{dip}}^{\mathrm{add}} \le 0.31$, and $Z_{\mathrm{tail}} = 3h + 1$ (with the two-point pair $S_{\mathrm{active}} = \{-2h, -h\}$ taking $\min\bigl(|\Delta_h^{(3)}\sigma_{\mathrm{Mish}}(-2h)|, -\Delta_h^{(3)}\sigma_{\mathrm{Mish}}(-h)\bigr)$, nonzero for all $h \neq h_* \approx 0.17972$). Non-monotone smooth ramps ($\mathrm{GELU}$, $\mathrm{SiLU}$, and $\mathrm{Mish}$) satisfy $\varepsilon_{\mathrm{dip}}(h) < w_{\min}(h)$ at macroscopic $1$-cochain stencil widths $h \ge 2\text{--}3$, strictly above the crossovers $h \approx 1.56\text{--}2.37$. At $h = 1$, their active floors evaluate to $\kappa_3 \approx 0.16264$ ($\mathrm{SiLU}$), $\approx 0.41088$ (exact $\mathrm{GELU}$), and $-\Delta_1^{(3)}\sigma_{\mathrm{Mish}}(-1) \approx 0.34793$ (pair floor $\approx 0.20740$ on $\{-2, -1\}$). Likewise, the $\tanh$-approximation $\mathrm{GELU}_{\tanh}(z) = \frac{1}{2}z\bigl(1 + \tanh(\sqrt{2/\pi}(z + 0.044715 z^3))\bigr)$ attains minimum $-0.17004$ ($\varepsilon_{\mathrm{dip}}^{\mathrm{add}} \le 0.171$), super-exponential tail for $r \ge Z_{\mathrm{tail}} = 3h$, and $|\Delta_1^{(3)}\mathrm{GELU}_{\tanh}(-1)| \approx 0.41017$, with Table~\ref{tab:ch7-activation-witnesses} displaying its closed-form rational/exponential witness at $h = 3$.

Instantiating Part~IV's condition $0 \le \varepsilon_{\mathrm{dip}} < w_{\min} := \kappa_3/(8h)$ (Theorem~\ref{thm:ch10-autonomous-m2-cesgd}) highlights the role of finite scale $h$. Because $w_{\min}^{\mathrm{GELU}}(h) < 1/8 = 0.125 < 0.12890$ for all $h > 0$, GELU's uniform-in-$h$ slope floor $0.13$ never satisfies $\varepsilon_{\mathrm{dip}} < w_{\min}$. Using the exact scale-$h$ dip $\varepsilon_{\mathrm{dip}}(h)$ instead clears the condition at $h \ge 2$ for GELU ($\varepsilon_{\mathrm{dip}}(2) \approx 0.08117 < 0.11363$) and Mish singleton ($\{-h\}$: $0.09710 < 0.09887$), and at $h \ge 3$ for SiLU ($0.07474 < 0.10191$) and Mish pair ($\{-2h, -h\}$: $0.08336 < 0.10685$). In particular, evaluating at scale $h = 3$ certifies the strict ignition gap $0 \le \varepsilon_{\mathrm{dip}}/3 < w_{\min}(3)$ purely by calculus-free rational and exponential inequalities across $\mathrm{SiLU}$ ($\frac{29}{300} < \frac{1}{10} = w_{\min}$, $\kappa_3 = \frac{12}{5}$), $\mathrm{Mish}$ ($\frac{8}{75} < \frac{7}{60} = w_{\min}$, $\kappa_3 = \frac{14}{5}$; Appendix~\ref{app:proofs}), and $\mathrm{GELU}_{\tanh}$ ($\varepsilon_{\mathrm{dip}}^{\mathrm{add}} = \frac{21}{100}$, slope dip $\varepsilon_{\mathrm{dip}}(3) = \frac{7}{100} < \frac{29}{240} = w_{\min}$, $\kappa_3 = \frac{29}{10}$, $S_{\mathrm{active}} = \{-3\}$, $Z_{\mathrm{tail}} = 9$), connecting directly into Part~IV's ignition premise. Across all $h > 0$, anchor $z_2 = 0$ directly certifies $\bar{S}_{\mathrm{sym},\sigma,h}(0) \ge 0.5 > 2 w_{\min}$.

Because any order-$q$ finite-difference stencil $\Delta_h^{(q)}$ ($q \ge 2$) annihilates constants---and every higher-order forward difference $\Delta_h^{(q)}$ annihilates affine trends of degree $\le q - 1$---zero-mean mother wavelets remove constant DC offsets on symmetric data instead of mixing background density into localized coupling. This structural cancellation allows the single abstract axiom~\textup{(\textbf{M2})} to govern spatial localization uniformly across smooth and piecewise-linear activations.

\begin{remark}[Finite-Ensemble Abel Summation Wavelet Bridge]
\label{rem:ch7-abel-ensemble-bridge}
On a redundant fiber of shifted units $z_j := z + j\delta$ ($\delta := h/M$, $M \ge 1$, $h > 0$), discrete summation by parts on the finite lattice---Abel's identity $\sum_{j=0}^{M-1} a_j(b_{j+1} - b_j) = a_M b_M - a_0 b_0 - \sum_{j=0}^{M-1}(a_{j+1} - a_j)b_{j+1}$---together with the exact alternating-binomial stencil identity $\Delta_h^{(q-1)} F(z) = \sum_{i=0}^{q-1}(-1)^{q-1-i}\binom{q-1}{i}F(z + ih)$ converts weighted combinations of pointwise unit slopes directly into localized higher-order forward wavelet stencils $\Delta_h^{(q)}\sigma$ with zero $h \to 0$ limit. Concretely, for $\mathrm{ReLU}$'s piecewise-constant slope indicator $g_{\mathrm{ReLU}}(u) := \mathbf{1}_{u > 0}$, the finite ensemble sum $S_{M,h}(g_{\mathrm{ReLU}})(z) := \delta\sum_{j=0}^{M-1} \mathbf{1}_{z + j\delta > 0}$ crosses $0$ in at most one grid cell, yielding $0 \le \Delta_h^{(1)}\mathrm{ReLU}(z) - S_{M,h}(g_{\mathrm{ReLU}})(z) \le \delta$ (exact outside $(-h, 0]$), so applying $\Delta_h^{(q-1)}$ reproduces $\Delta_h^{(q)}\mathrm{ReLU}(z)$ within $2^{q-1}\delta$ for every $q \ge 1$ ($\delta, 2\delta, 4\delta$ at $q = 1, 2, 3$). More generally, for any $\sigma, g : \mathbb{R} \to \mathbb{R}$ obeying the finite-scale secant-to-slope bracket $|\delta g(u) - (\sigma(u + \delta) - \sigma(u))| \le \frac{1}{2}L_1\delta^2$, the alternating-binomial slope ensemble $\delta\sum_{j=0}^{M-1}\sum_{i=0}^{q-1}(-1)^{q-1-i}\binom{q-1}{i}g(z + ih + j\delta)$ reproduces $\Delta_h^{(1)}\sigma(z)$ within $\frac{1}{2}L_1 h\delta$ and every order-$q$ ($q \ge 2$) mother wavelet $\Delta_h^{(q)}\sigma(z)$ within $2^{q-2} L_1 h\delta$ (and hence directly targets every~\textup{(\textbf{M2})} wavelet stencil). This directly bridges pointwise unit responses and finite-$h$ mother-wavelet localization without continuum smoothing or differentiation.
\end{remark}

Section~\ref{sec:ch3-redundant-energy} now pairs spatial mother-wavelet localization with the internal readout geometry of a redundant $k$-unit fiber, showing how coherent mean elevation passively dilutes within-fiber variance while high-frequency dipole synthesis pays an exact tension--split cost.

%% file: chapters/ch08_uncertainty/index.tex
\input{chapters/ch08_uncertainty/s03_mean_variance_fiber_dilution}

%% file: chapters/ch08_uncertainty/s03_mean_variance_fiber_dilution.tex
\subsection{Redundancy Uncertainty}
\label{sec:ch3}
\label{sec:ch3-redundant-energy}

Redundancy across parallel units inside a fiber~\textup{(\textbf{M1})} creates a natural split between coherent signal and sign-cancelling internal variance. Factor the scalar readouts of a $k$-unit redundant block as $v_j = a_j v_{\mathrm{out}}$ with $\sum_{j=1}^k a_j = 1$, and center the incoming weights at $\bar{w} = \frac{1}{k}\sum_{j=1}^k w_j$. Whenever all $k$ incoming weights match $\bar{w}$, every share vector $a$ computes the exact same coarse predictor $v_{\mathrm{out}}\sigma(\langle \bar{w}, x \rangle)$. Yet Cauchy--Schwarz anchors $\sum_{j=1}^k a_j^2$ uniquely at the Kronecker symmetry floor $1/k$ when $a_1 = \dots = a_k = 1/k$. Any energy above that floor---the excess tension $\Delta\tau_k(a) = \sum_{j=1}^k (a_j - \frac{1}{k})^2$---represents sign-cancelling readout variance that stays invisible on the tied fiber while pairing conjugately with transverse weight spread $\sum_{j=1}^k \|w_j - \bar{w}\|_2^2$ whenever the block synthesizes high-frequency residuals (Proposition~\ref{prop:ch8-tension-split-uncertainty}).

\begin{definition}[Redundancy Tension and Transverse Fiber Spread]
\label{def:redundancy-tension}
Consider a $k$-unit redundant block ($k \ge 1$) over $\mathcal{X} = \mathbb{R}^{d_{\mathrm{in}}}$ with activation $\sigma : \mathbb{R} \to \mathbb{R}$, weights $w_1, \dots, w_k \in \mathcal{X}$, and readouts $(v_1, \dots, v_k) \in \mathbb{R}^k$.
\begin{enumerate}[label=\textup{(\arabic*)},leftmargin=2em,itemsep=4pt]
  \item Set $\bar{w} := \frac{1}{k}\sum_{j=1}^k w_j$ and $\Delta w_j := w_j - \bar{w}$. The \emph{block} and \emph{coarse centroid predictors} are
  \begin{align}
  f_\theta(x) &\;:=\; \sum_{j=1}^k v_j\,\sigma(\langle w_j, x \rangle), \nonumber\\
  f_{\mathrm{coarse}}(x) &\;:=\; \Bigl(\sum_{j=1}^k v_j\Bigr)\sigma(\langle \bar{w}, x \rangle).
  \end{align}
  \item For normalized shares $v_j = a_j v_{\mathrm{out}}$ ($v_{\mathrm{out}} \neq 0$, $\sum_{j=1}^k a_j = 1$), the \emph{Redundancy Tension}, \emph{excess tension}, and \emph{renormalized tension} are
  \begin{align}
  \tau_k(a) &\;:=\; \sum_{j=1}^k a_j^2, \nonumber\\
  \Delta\tau_k(a) &\;:=\; \tau_k(a) - \frac{1}{k} \;=\; \sum_{j=1}^k \Bigl(a_j - \frac{1}{k}\Bigr)^2, \nonumber\\
  \tilde{\tau}_k(a) &\;:=\; k\,\tau_k(a) \;=\; 1 + k\,\Delta\tau_k(a).
  \end{align}
\end{enumerate}
\end{definition}

Here $\sum_{j=1}^k \Delta w_j = 0$, and Cauchy--Schwarz gives $\tau_k(a) \ge 1/k$, $\Delta\tau_k(a) \ge 0$, and $\tilde{\tau}_k(a) \ge 1$. This encompasses both normalized shares $v_j = a_j v_{\mathrm{out}}$ ($v_{\mathrm{out}} \neq 0$, $\sum_{j=1}^k a_j = 1$), where Definition~\ref{def:redundancy-tension}\textup{(1)} reduces to $f_\theta(x) = \sum_{j=1}^k a_j v_{\mathrm{out}}\,\sigma(\langle w_j, x \rangle)$ and $f_{\mathrm{coarse}}(x) = v_{\mathrm{out}}\,\sigma(\langle \bar{w}, x \rangle)$, and zero-sum dipoles ($\sum_{j=1}^k v_j = 0$), where $f_{\mathrm{coarse}} \equiv 0$ identically.

This tension trade-off raises an immediate dynamical puzzle. Under zero-mean Gaussian initialization, independent readouts $v_1, \dots, v_k$ produce a small net sum $v = \sum_{j=1}^k v_j$ of scale $O(\sqrt{k})$ alongside dispersion of scale $O(k)$. Excess tension $\Delta\tau$ therefore begins large ($\approx 1$ or higher), seemingly wide open to memorization. Remarkably, ordinary SGD dilutes that relative variance-to-signal ratio $\Delta\tau = D / \|v\|^2$ passively instead of amplifying readout dispersion, even without weight decay.

On a symmetric $k$-copy fiber where incoming weights match ($w_1 = \dots = w_k = \bar{w}$), all $k$ copies share one hidden activation and receive a common readout gradient $g_v$. Splitting vector readout energy into coherent mean and zero-sum variance yields the Level-1 Kronecker conservation and shear dilution law: coherent updates amplify the mean readout $k$-fold while conserving centered variance $D^+ = D$ identically in $T^{(2)}$ Carry, diluting excess tension passively as $\Delta\tau^+ = \Delta\tau\,\|v\|^2 / \|v - k\eta g_v\|^2$. Parts~III--IV lift this conservation law without weight-tying to general~\textup{(\textbf{M1})+(\textbf{M2})} multistage networks from untied Rademacher initialization, via adjoint annihilation $V^\top(A_{\ell+1}(0) H_\perp) = 0$ against the initial stage carrier $W_0 = A_{\ell+1}(0)$ ($W_{\ell+1}(0)$ for dense MLPs).

\begin{definition}[Vector Fiber Mean--Variance Readout Energy]
\label{def:fiber-mv-energy}
Let $(E, \langle \cdot, \cdot \rangle)$ be a real inner-product space and let $v_1, \dots, v_k \in E$ ($k \ge 1$) be the readout vectors of a $k$-copy redundant fiber. Define:
\begin{enumerate}[label=\textup{(\arabic*)},leftmargin=2em,itemsep=2pt]
  \item the \emph{net readout} $v := \sum_{j=1}^k v_j$, \emph{per-copy mean} $\bar{v} := \frac{1}{k}v$, and \emph{redundant variance energy}
  \begin{equation}
  D \;:=\; \sum_{j=1}^k \|v_j - \bar{v}\|^2 \;\ge\; 0;
  \end{equation}
  \item whenever $v \neq 0$, the vector \emph{excess tension} $\Delta\tau := D / \|v\|^2$.
\end{enumerate}
\end{definition}

When $E = \mathbb{R}$ and $v_j = a_j v_{\mathrm{out}}$, $\Delta\tau$ reduces to $\Delta\tau_k(a)$ of Definition~\ref{def:redundancy-tension}. For zero-sum dipoles ($v = 0$), the variance energy $D$ remains well-defined while $\Delta\tau = D / \|v\|^2$ is undefined.

\begin{theorem}[Redundant-Energy Shear Dilution]
\label{thm:3-5-redundant}
Under Definition~\ref{def:fiber-mv-energy}, let an aligned $k$-copy fiber undergo a shared-gradient update $v_j^+ := v_j - \eta g_v$ ($j = 1, \dots, k$) for arbitrary $\eta \in \mathbb{R}$, shared gradient $g_v \in E$, activation $\sigma$, and loss. Write $v^+ := \sum_{j=1}^k v_j^+$, $\bar{v}^+ := v^+/k$, and $D^+ := \sum_{j=1}^k \|v_j^+ - \bar{v}^+\|^2$. Then:
\leavevmode
\begin{enumerate}[label=\textup{(\arabic*)},leftmargin=2em,itemsep=2pt]
  \item \emph{Orthogonal mean--variance split:}
  \begin{equation}
  \sum_{j=1}^k \|v_j\|^2 \;=\; \frac{1}{k}\|v\|^2 + D,
  \end{equation}
  with $D \ge 0$ and $D = 0 \iff \forall j \in \{1, \dots, k\},\; v_j = \bar{v}$ (the unique Kronecker norm minimizer at fixed $v$).
  \item \emph{Exact variance conservation and coherent dilution:} $v^+ = v - k\eta g_v$ while $D^+ = D$ holds identically. Whenever $v \neq 0$ and $v^+ \neq 0$, excess tension $\Delta\tau^+ := D^+ / \|v^+\|^2$ obeys
  \begin{equation}
  \Delta\tau^+ \;=\; \Delta\tau \cdot \frac{\|v\|^2}{\|v - k\eta g_v\|^2}.
  \end{equation}
\end{enumerate}
\end{theorem}

Theorem~\ref{thm:3-5-redundant}\textup{(1)} splits total readout energy $\sum_{j=1}^k \|v_j\|^2$ orthogonally into \emph{coherent mean energy} $\frac{1}{k}\|v\|^2$---which alone determines $f_{\mathrm{coarse}}(x) = v\,\sigma(\langle \bar{w}, x \rangle)$ and scales as $1/k$---and \emph{incoherent variance energy} $D$. Subtracting $\eta g_v$ from every unit advances the mean by $\bar{v}^+ = \bar{v} - \eta g_v$ (so $v^+ = v - k\eta g_v$) while preserving every centered deviation identically:
\begin{equation*}
v_j^+ - \bar{v}^+ \;=\; (v_j - \eta g_v) - (\bar{v} - \eta g_v) \;=\; v_j - \bar{v}.
\end{equation*}
Hence $D^+ = D$ holds for every activation $\sigma \in \JM$, every loss, and every finite step size $\eta$.

Under i.i.d.\ zero-mean initialization of per-coordinate variance $\sigma_v^2 > 0$ (Gaussian $\mathcal{N}(0, \sigma_v^2 I_d)$ or Rademacher $\pm\sigma_v$), $\mathbb{E}[\|v\|^2] = k d \sigma_v^2$ and $\mathbb{E}[D] = (k - 1)d\sigma_v^2$ give the expected-energy ratio $\mathbb{E}[D]/\mathbb{E}[\|v\|^2] = (k - 1)/k$ (distinct from the pointwise ratio expectation $\mathbb{E}[D/\|v\|^2]$, which equals $\frac{k-1}{k}\frac{d}{d-2}$ for Gaussian $d \ge 3$ and need not be finite in low dimension or at $v = 0$). Once $-g_v$ aligns with coherent valley signal, $\|v - k\eta g_v\|^2$ grows quadratically in $k\eta$, diluting $\Delta\tau^+ = D / \|v^+\|^2$ inversely with $\|v^+\|^2$ and raising readout SNR $\|v^+\|^2 / D$ passively without shrinking $D$. By contrast, isotropic weight decay $v_j^+ = (1 - \lambda\eta)v_j$ multiplies both $\|v\|^2$ and $D$ by $(1 - \lambda\eta)^2$, leaving $\Delta\tau$ unchanged.

Coherent elevation of $v$ above invariant $D$ drives passive relative SNR growth ($\Delta\tau^+ = D / \|v^+\|^2 \le \varepsilon$ whenever $\|v^+\|^2 \ge D/\varepsilon$) while leaving the absolute variance--split product $D\sum_j \|w_j - \bar{w}\|_2^2$ unchanged at fixed $D$. This forms \emph{Level~1} of mean elevation under Ratchet Flow (Table~\ref{tab:mean-variance-ratchet-levels} in Chapter~\ref{sec:ratchet-flow-semigroup}). Parts~III--IV lift this exact aligned-fiber conservation law to rank-$1$ interface permeability (Chapter~\ref{sec:ratchet-flow-semigroup}), Grassmannian alignment $\rho_{\mathrm{align}} = \prod_{i=1}^{C-1}\cos^2\theta_i$ (Theorem~\ref{prop:ch10-general-dim-ratchet-and-pinching}), and full simultaneous~\textup{(\textbf{M1})+(\textbf{M2})} trajectories from untied Rademacher initialization (Chapter~\ref{sec:antilazy-ratchet-metric}) via $V^\top(W_0 H_\perp) = 0$ with $W_0 = A_{\ell+1}(0)$.

\begin{remark}
\label{rem:ch3-worked-dilution}
Take $k = 4$ aligned scalar readouts initialized at $v_{\mathrm{ex}} = (1, -1, 1, 0)$ (net sum $v_{\mathrm{sum}} = 1$, mean $\bar{v} = \frac{1}{4}$):
\begin{equation*}
\sum_{j=1}^4 v_j^2 \;=\; 3 \;=\; \frac{1}{4}\cdot 1^2 \;+\; \frac{11}{4},
\qquad
\Delta\tau \;=\; \frac{D}{v_{\mathrm{sum}}^2} \;=\; \frac{11}{4} \;=\; 2.75,
\end{equation*}
locking over $91\%$ of initial energy in incoherent variance $D$. One coherent step $-\eta g_v = +1$ yields $v_{\mathrm{ex}}^+ = (2, 0, 2, 1)$ ($v_{\mathrm{sum}}^+ = 5$, $\bar{v}^+ = \frac{5}{4}$) while preserving $(v_j^+ - \bar{v}^+) = (\frac{3}{4}, -\frac{5}{4}, \frac{3}{4}, -\frac{1}{4})$ and $D^+ = \frac{11}{4}$. Excess tension collapses $25$-fold to $\Delta\tau^+ = \frac{11/4}{5^2} = 0.11$, boosting normalized-output SNR $v_{\mathrm{sum}}^2 / D$ by $25\times$ (from $\frac{4}{11}$ to $\frac{100}{11}$) without shrinking $D$. Because $\Delta\tau_k(a)\,v_{\mathrm{sum}}^2 = D$ cancels $v_{\mathrm{sum}}^2$ identically, growing $v_{\mathrm{sum}} : 1 \to 5$ delivers $25\times$ relative SNR dilution while leaving absolute variance energy $D = \frac{11}{4}$ unchanged.
\end{remark}

We now quantify the static trade-off between Redundancy Tension and transverse weight spread. Work in Definition~\ref{def:redundancy-tension} over a real inner-product space $(X, \langle\cdot,\cdot\rangle)$ (with $\|\cdot\| = \|\cdot\|_2$ on $\mathbb{R}^{d_{\mathrm{in}}}$), fixing $k \ge 1$, $v_{\mathrm{out}} \in \mathbb{R} \setminus \{0\}$, shares $\sum_{j=1}^k a_j = 1$, weights $w_1, \dots, w_k \in X$, $\bar{w} = \frac{1}{k}\sum_{j=1}^k w_j$, and $\Delta w_j = w_j - \bar{w}$. Assume $\sigma : \mathbb{R} \to \mathbb{R}$ is globally $L_\sigma$-Lipschitz ($L_\sigma > 0$). Let samples $x_1, \dots, x_N \in X$, weights $p_1, \dots, p_N \ge 0$, and targets $Y_1, \dots, Y_N \in \mathbb{R}$ satisfy, for a separation margin $\eta_{\mathrm{high}} > 0$,
\begin{equation*}
  \sum_{i=1}^N p_i\bigl(Y_i - f_{\mathrm{coarse}}(x_i)\bigr)^2 \;\ge\; \eta_{\mathrm{high}}^2,
  \qquad
  \sum_{i=1}^N p_i\bigl(f_\theta(x_i) - Y_i\bigr)^2 \;\le\; \Bigl(\frac{\eta_{\mathrm{high}}}{2}\Bigr)^2.
\end{equation*}
Intuitively, when $k$ redundant neurons share a representation, matching a high-frequency target forces a quantitative trade-off: the block must either assign unequal, opposing output shares across units (raising excess tension $\Delta\tau_k$) or drive finite weight splitting apart across fibers (raising transverse spread $\sum_j \|\Delta w_j\|^2$). Proposition~\ref{prop:ch8-tension-split-uncertainty}\textup{(2)} captures both regimes globally: when the equal-share second-jet packet cancels---at a zero-curvature inflection node or on a single affine ray---this trade-off yields the exact $1/4$ excess-tension--times--split floor~\textup{(2a)}, while on active curved or kink-adjacent shells it widens into an all-scale two-channel dichotomy~\textup{(2b)}.

Write $S := \sum_{j=1}^k \|\Delta w_j\|^2$ and decompose $f_\theta(z) - f_{\mathrm{coarse}}(z) = u(z) + s(z)$ into its asymmetric dipole channel and equal-share second-jet packet,
\begin{equation*}
  u(z) \;:=\; v_{\mathrm{out}}\sum_{j=1}^k \Bigl(a_j - \frac{1}{k}\Bigr)\bigl(\sigma(\langle w_j, z\rangle) - \sigma(\langle \bar{w}, z\rangle)\bigr),
  \qquad
  s(z) \;:=\; \frac{v_{\mathrm{out}}}{k}\sum_{j=1}^k \bigl(\sigma(\langle w_j, z\rangle) - \sigma(\langle \bar{w}, z\rangle)\bigr).
\end{equation*}
For part~\textup{(2b)}, call the splits \emph{antipodal-paired} if $\Delta w_{2m-1} + \Delta w_{2m} = 0$ for $1 \le m \le \lfloor k/2\rfloor$ (with $\Delta w_k = 0$ if $k$ is odd), and say $\sigma$ obeys a \emph{$\kappa_2$-second-difference bound} ($\kappa_2 \ge 0$) if $|\Delta_\delta^{(2)}\sigma(z_0 - \delta)| \le \kappa_2\,\delta^2$ for all $z_0, \delta \in \mathbb{R}$.

\begin{proposition}[Lipschitz Tension--Split Uncertainty Bound]
\label{prop:ch8-tension-split-uncertainty}
In the setting above, with $\sum_{j=1}^k \Delta w_j = 0$:
\leavevmode
\begin{enumerate}[label=\textup{(\arabic*)},leftmargin=2em,itemsep=2pt]
  \item \emph{All-regime raw-tension floor:} For any $R > 0$ obeying $\sum_{i=1}^N p_i \|x_i\|^2 \le R^2$, we have $S > 0$ and
  \begin{equation}
    \tau_k(a)\,S
    \;\ge\; \frac{\eta_{\mathrm{high}}^2}{4 L_\sigma^2 v_{\mathrm{out}}^2 R^2}.
  \end{equation}
  \item \emph{All-scale two-channel wavelet trade-off:} Under the split $f_\theta - f_{\mathrm{coarse}} = u + s$:
  \begin{enumerate}[label=\textup{(\alph*)},leftmargin=1.8em,itemsep=2pt,topsep=2pt]
    \item \emph{Silenced second-jet node:} If $\sum_{i=1}^N p_i \|x_i\|^2 \le R^2$ ($R > 0$) and $s(x_i) = 0$ for all $i \in [N]$, then $\Delta\tau_k(a) > 0$ and
    \begin{equation}
      \Delta\tau_k(a)\,S
      \;\ge\; \frac{\eta_{\mathrm{high}}^2}{4 L_\sigma^2 v_{\mathrm{out}}^2 R^2}.
    \end{equation}
    \item \emph{Global two-channel dichotomy:} If the splits are antipodal-paired, $\sigma$ obeys the $\kappa_2$-second-difference bound, $\sum_{i=1}^N p_i = 1$, and $\|x_i\| \le R$ ($R > 0$) for all $i$, then
    \begin{equation}
      \max\!\left(
        \Delta\tau_k(a)\,S,\;\;
        \frac{\kappa_2^2 R^2}{4 k^2 L_\sigma^2}\,S^2
      \right)
      \;\ge\; \frac{\eta_{\mathrm{high}}^2}{16 L_\sigma^2 v_{\mathrm{out}}^2 R^2}.
    \end{equation}
  \end{enumerate}
\end{enumerate}
\end{proposition}

Specifically, part~\textup{(1)} follows from $(f_\theta(z) -\allowbreak f_{\mathrm{coarse}}(z))^2 \le\allowbreak L_\sigma^2 v_{\mathrm{out}}^2 \|z\|^2\,\tau_k(a)\,S$ ($\forall\,z \in X$) and its weighted sum $\sum_{i=1}^N p_i(f_\theta(x_i) -\allowbreak f_{\mathrm{coarse}}(x_i))^2 \le\allowbreak L_\sigma^2 v_{\mathrm{out}}^2 R^2\,\tau_k(a)\,S$ (constant $1/4$). Part~\textup{(2a)} likewise achieves constant $1/4$ using only $L_\sigma$-Lipschitz continuity. In part~\textup{(2b)}, at every scale $S \ge 0$ with no split-tube restriction, the two channels satisfy
\[
  L_\sigma |v_{\mathrm{out}}| R\,\sqrt{\Delta\tau_k(a)\,S}
  \;+\; \frac{|v_{\mathrm{out}}|\,\kappa_2 R^2}{2k}\,S
  \;\ge\; \frac{\eta_{\mathrm{high}}}{2},
\]
yielding the $1/16$ maximum dichotomy above. In particular, whenever $\frac{|v_{\mathrm{out}}|\,\kappa_2 R^2}{2k}\,S \le \frac{1}{4}\eta_{\mathrm{high}}$, we have $\Delta\tau_k(a) > 0$ and $\Delta\tau_k(a)\,S \ge \frac{\eta_{\mathrm{high}}^2}{16 L_\sigma^2 v_{\mathrm{out}}^2 R^2}$, whereas an equal-share tied fiber ($\Delta\tau_k(a) = 0$, $\kappa_2 > 0$) forces $S \ge \frac{k\,\eta_{\mathrm{high}}}{|v_{\mathrm{out}}|\,\kappa_2 R^2}$.

Proposition~\ref{prop:ch8-tension-split-uncertainty}\textup{(2)} connects fiber redundancy directly to the graded mother-wavelet hierarchy $\JM = \{\JMk{q}\}_{q \ge 2}$ of Section~\ref{sec:ch2-wavelets}. Because $\sum_{j=1}^k \Delta w_j = 0$ annihilates every affine first-jet response along the centroid $z_0 := \langle\bar{w}, z\rangle$, the equal-share channel $s(z)$ is a pure higher-jet wavelet packet: on every antipodal pair $\Delta w_{j'} = -\Delta w_j$ with offset $h_j := \langle\Delta w_j, z\rangle$,
\[
  \bigl(\sigma(z_0 + h_j) - \sigma(z_0)\bigr) + \bigl(\sigma(z_0 - h_j) - \sigma(z_0)\bigr)
  \;=\; \Delta_{h_j}^{(2)}\sigma(z_0 - h_j).
\]
Consequently, $s(x_i) = 0$ holds at \emph{all} finite scales whenever $\Delta_{h_j}^{(2)}\sigma(z_0 - h_j) = 0$---both for any odd $\JMk{2}$ mother wavelet centered at its zero-curvature inflection node $z_0 = 0$ under antipodal pairing ($\sigma(h_j) + \sigma(-h_j) = 0$) and for any piecewise-linear $\JMk{3}$ ramp mother wavelet outside its active kink shell, where all $w_j$ share one affine ray---triggering the tube-free $1/4$ floor of part~\textup{(2a)} directly. Across active curved or kink-adjacent shells where $\Delta_{h_j}^{(2)}\sigma \neq 0$, part~\textup{(2b)} eliminates any perturbative split-tube restriction via the derivative-free channel bounds
\begin{align*}
  |s(z)| &\;\le\; \frac{|v_{\mathrm{out}}|\,\kappa_2}{2k}\|z\|^2\sum_{j=1}^k \|\Delta w_j\|^2, &
  \bigl(u(z)/v_{\mathrm{out}}\bigr)^2 &\;\le\; \Delta\tau_k(a)\,L_\sigma^2 \|z\|^2\sum_{j=1}^k \|\Delta w_j\|^2,
\end{align*}
showing that $1/k$ fiber dilution suppresses the symmetric second-jet packet across all scales (e.g.\ $\tanh \in \JMk{2}$ satisfies $|\Delta_\delta^{(2)}\tanh(z_0 - \delta)| \le 2\tanh^2\delta \le 2\delta^2$ globally with $\kappa_2 = 2$ and $L_\sigma = 1$; Appendix~\ref{app:proofs}), complementing \textup{(2a)}'s regularity-free $\JMk{3}$ / silenced-node $1/4$ floor.

\begin{remark}[Principle~2 smooth-slice carrier for unpaired packets]
\label{rem:ch8-principle2-unpaired}
For general unpaired $k$-packet splits, the same $1/16$ dichotomy and channel bound hold (with $L_\sigma'$ replacing $\kappa_2$) on Principle~2 smooth slices admitting a first-jet slope map $d_\sigma : \mathbb{R} \to \mathbb{R}$ with $|\sigma(z_0 + \delta) - \sigma(z_0) - d_\sigma(z_0)\delta| \le \frac{1}{2}L_\sigma'\delta^2$ (e.g.\ $\tanh$ with $d_{\tanh}(z) = 1 - \tanh^2 z$, $L_\sigma' = 2$; Appendix~\ref{app:proofs}).
\end{remark}

\begin{example}[Mother-Wavelet Dipole Witnesses in $\JMk{2}$ and $\JMk{3}$]
\label{ex:ch8-dipole-witnesses}
On $X = \mathbb{R}$ with $k = 2$, inputs $x = (-1, 1)$, uniform weights $p = (\frac{1}{2}, \frac{1}{2})$ ($R = 1$), target $Y(x_i) = \eta_{\mathrm{high}} x_i$ ($\eta_{\mathrm{high}} > 0$), $v_{\mathrm{out}} \neq 0$, antisymmetric shares $a = (\frac{1}{2} + \alpha, \frac{1}{2} - \alpha)$, and antipodal weights $w = (\delta, -\delta)$ ($\delta > 0$), we have $\sum_{j=1}^2 a_j = 1$, $\bar{w} = 0$, and $\Delta\tau_2(a)(w_1^2 + w_2^2) = 4\alpha^2\delta^2$. For any odd mother wavelet $\sigma \in \JMk{2}$ with $\sigma(\delta) > 0$, oddness silences the equal-share packet identically at \emph{every} finite scale $\delta > 0$ ($\Delta_\delta^{(2)}\sigma(-\delta) = \sigma(\delta) - 2\sigma(0) + \sigma(-\delta) = 0$, so $s(x_i) \equiv 0$ and $f_{\mathrm{coarse}} \equiv 0$); setting $\alpha := \frac{\eta_{\mathrm{high}}}{4 v_{\mathrm{out}}\sigma(\delta)}$ attains separation $\eta_{\mathrm{high}}^2$ and boundary fit $(\eta_{\mathrm{high}}/2)^2$ with
\begin{equation*}
  \Delta\tau_2(a)(w_1^2 + w_2^2)
  \;=\; \frac{\eta_{\mathrm{high}}^2}{4 v_{\mathrm{out}}^2}\Bigl(\frac{\delta}{\sigma(\delta)}\Bigr)^{\!2},
\end{equation*}
saturating Proposition~\ref{prop:ch8-tension-split-uncertainty}\textup{(2a)} with zero split-tube restriction. Specializing to $\sigma = \tanh \in \JMk{2}$ ($L_\sigma = 1$), $0 < \tanh\delta \le \delta$ gives $\Delta\tau_2(a)(w_1^2 + w_2^2) \ge \frac{\eta_{\mathrm{high}}^2}{4 v_{\mathrm{out}}^2}$ for all $\delta > 0$ (and $\in [\frac{1}{4}, \frac{9}{16}]\frac{\eta_{\mathrm{high}}^2}{v_{\mathrm{out}}^2} \subset [\frac{1}{4}, 1]\frac{\eta_{\mathrm{high}}^2}{v_{\mathrm{out}}^2}$ for all $\delta \in (0, \frac{1}{2}]$, since $1 \le \delta/\tanh\delta \le 1 + \delta \le \frac{3}{2}$).

Conversely, for the unit-kink ramp $\sigma = \phi_+ \in \JMk{3}$ ($v_{\mathrm{out}} > 0$) centered directly on the kink $\bar{w} = 0$, $\Delta_\delta^{(2)}\phi_+(-\delta) = \delta \neq 0$; choosing $\alpha = 1$ and $\delta = \frac{3\eta_{\mathrm{high}}}{5 v_{\mathrm{out}}}$ attains the same separation and boundary fit with $\Delta\tau_2(a)(w_1^2 + w_2^2) = \frac{36}{25}\frac{\eta_{\mathrm{high}}^2}{v_{\mathrm{out}}^2}$.
\end{example}

\begin{figure}[ht]
\centering
\resizebox{\textwidth}{!}{\input{figures/fig8_kronecker_haar_and_uncertainty.tex}}
\caption{Parameter-side Kronecker bands and Redundancy-Tension uncertainty (Chapters~\ref{sec:ch1}--\ref{sec:ch2}): \textbf{(a)}~explicit orthogonal $4$-unit Kronecker Haar basis ($\Pi_0, \Pi_1, \Pi_2$) realizing $U_0 \le U_1 \le U_2$ (Remark~\ref{rem:ch1-concrete-kronecker}); \textbf{(b)}~the Redundancy-Tension--Frequency trade-off hyperbola $\Delta\tau_k(a)\sum_j\|\Delta w_j\|^2 \ge C\eta_{\mathrm{high}}^2$, where $C = (16 L_\sigma^2 v_{\mathrm{out}}^2 R^2)^{-1}$ in the bounded-packet regime and $C = (4 L_\sigma^2 v_{\mathrm{out}}^2 R^2)^{-1}$ when $s \equiv 0$ (Proposition~\ref{prop:ch8-tension-split-uncertainty}\textup{(2)}). Odd $\JMk{2}$ dipole splitting annihilates the equal-share packet ($\Delta_\delta^{(2)}\sigma(-\delta) = 0$) and exchanges coherent mean energy for excess fiber tension at or above coefficient $\frac{1}{4}$ for every finite $\delta > 0$ at $L_\sigma = R = 1$ (Example~\ref{ex:ch8-dipole-witnesses}).}
\label{fig:kronecker-uncertainty}
\end{figure}
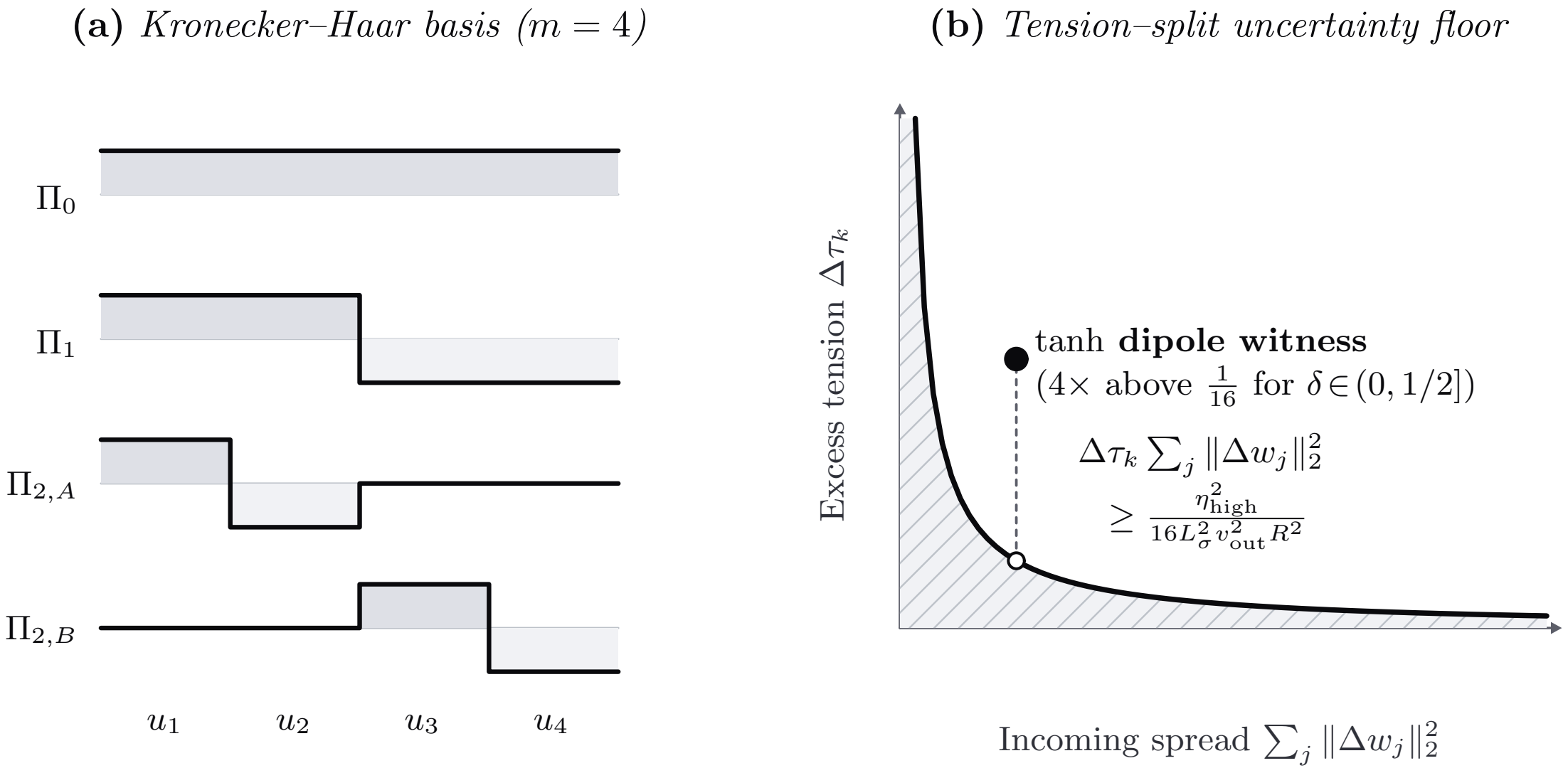

\paragraph{Bibliographical notes.}
Piecewise-constant step wavelets originate with Haar \cite{haar1910theorie}, while multiresolution wavelet frames, vanishing-moment admissibility, invariant scattering networks, and scale-versus-smoothness product inequalities trace to Bernstein, Jackson, Mallat \cite{mallat1989theory,mallat2009wavelet}, Daubechies \cite{daubechies1992ten}, and Bruna and Mallat \cite{arXiv:1203.1513,arXiv:2009.09907}. Classical universal approximation theorems for non-polynomial ridge superpositions originate with Cybenko \cite{doi:10.1007/BF02551274}, Barron \cite{doi:10.1109/18.256500}, and Pinkus \cite{pinkus-1999}. In neural-network training, empirical low-frequency preference (spectral bias) was documented by Rahaman et al.\ \cite{arXiv:1806.08734}, while cross-sample gradient coherence versus memorization was studied by Zhang et al.\ \cite{arXiv:1611.03530} and Chatterjee \cite{arXiv:2002.10657}. Propositions~\ref{rem:ch7-forward-diff-witnesses} and~\ref{prop:ch8-tension-split-uncertainty} together with Theorem~\ref{thm:3-5-redundant} place monotone and quasi-monotone activations uniformly within the discrete-jet mother-wavelet hierarchy $\JM$ and establish exact aligned-fiber shear dilution and tension--split uncertainty on redundant unit fibers~\textup{(\textbf{M1})}. Chapter~\ref{sec:data-scaling} next turns to the intrinsic data-Laplacian hierarchy~\textup{(\textbf{T1})}.

%% file: figures/fig8_kronecker_haar_and_uncertainty.tex
\begingroup
\linespread{1.0}\selectfont\normalfont\normalsize
\setlength{\unitlength}{1pt}%
\setlength{\parindent}{0pt}%
\definecolor{ink}{rgb}{0.04,0.04,0.05}%
\definecolor{slate}{rgb}{0.18,0.19,0.22}%
\definecolor{muted}{rgb}{0.24,0.25,0.28}%
\providecommand{\partsc}[1]{}\renewcommand{\partsc}[1]{{\small\color{slate}P{\scriptsize\kern0.05em A\kern0.05em R\kern0.05em T}~#1}}%
\providecommand{\partch}[1]{}\renewcommand{\partch}[1]{{\scalebox{0.90}{\small\itshape\color{slate} #1}}}%
\providecommand{\partnm}[1]{}\renewcommand{\partnm}[1]{{\small\bfseries\color{ink} #1}}%
\providecommand{\ptitle}[2]{}\renewcommand{\ptitle}[2]{{\small\textbf{(#1)}\ \textit{#2}}}%
\providecommand{\flbl}[1]{}\renewcommand{\flbl}[1]{{\small #1}}%
\providecommand{\fbf}[1]{}\renewcommand{\fbf}[1]{{\small\bfseries #1}}%
\providecommand{\fit}[1]{}\renewcommand{\fit}[1]{{\scalebox{0.90}{\small\itshape\color{slate} #1}}}%
\providecommand{\axlbl}[1]{}\renewcommand{\axlbl}[1]{{\footnotesize\color{slate} #1}}%
\providecommand{\fsm}[1]{}\renewcommand{\fsm}[1]{{\footnotesize #1}}%
\providecommand{\fsmbf}[1]{}\renewcommand{\fsmbf}[1]{{\footnotesize\bfseries #1}}%
\vbox to 218.00bp{\hbox to 456.00bp{\color{ink}%
  \begin{picture}(456.00,218.00)(0,0)%
    \put(0,0){\includegraphics[width=456.00bp,height=218.00bp]{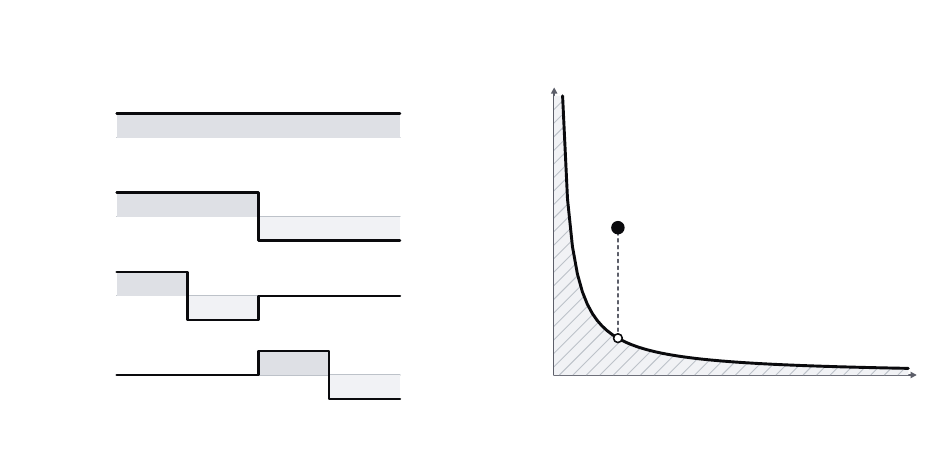}}%
    \put(19.00,194.00){\parbox{210.00bp}{\centering \ptitle{a}{Kronecker--Haar basis ($m = 4$)}}}
    \put(6.00,148.50){\parbox{44.00bp}{\raggedleft \fsm{$\Pi_0$}}}
    \put(6.00,110.50){\parbox{44.00bp}{\raggedleft \fsm{$\Pi_1$}}}
    \put(6.00,72.50){\parbox{44.00bp}{\raggedleft \fsm{$\Pi_{2,A}$}}}
    \put(6.00,34.50){\parbox{44.00bp}{\raggedleft \fsm{$\Pi_{2,B}$}}}
    \put(59.00,10.00){\parbox{28.00bp}{\centering \fsm{$u_{1}$}}}
    \put(93.00,10.00){\parbox{28.00bp}{\centering \fsm{$u_{2}$}}}
    \put(127.00,10.00){\parbox{28.00bp}{\centering \fsm{$u_{3}$}}}
    \put(161.00,10.00){\parbox{28.00bp}{\centering \fsm{$u_{4}$}}}
    \put(248.00,194.00){\parbox{206.00bp}{\centering \ptitle{b}{Tension--split uncertainty floor}}}
    \put(302.60,110.72){\parbox{108.00bp}{\raggedright \fsmbf{$\tanh$ dipole witness}}}
    \put(302.60,99.22){\parbox{134.00bp}{\raggedright \fsm{($4\times$ above $\tfrac{1}{16}$ for $\delta\!\in\!(0,1/2]$)}}}
    \put(314.00,81.00){\parbox{86.00bp}{\raggedright \fsm{$\Delta\tau_k \sum_j \|\Delta w_j\|_2^2$}}}
    \put(322.00,65.00){\parbox{82.00bp}{\raggedright \fsm{$\ge \frac{\eta_{\mathrm{high}}^2}{16 L_\sigma^2 v_{\mathrm{out}}^2 R^2}$}}}
    \put(271.00,5.00){\parbox{160.00bp}{\centering \axlbl{Incoming spread $\sum_j \|\Delta w_j\|_2^2$}}}
    \put(246.00,45.00){\rotatebox{90}{\parbox{120.00bp}{\centering \axlbl{Excess tension $\Delta\tau_k$}}}}%
  \end{picture}\hss}\vss}%
\endgroup

%% file: chapters/ch09_data_laplacians/index.tex
\section{Data Laplacians}
\label{sec:data-scaling}

Chapter~\ref{sec:ch2} resolved the parameter-side symmetry bands $\Pi_s$, the graded jet-mother hierarchy $\JM$, and Redundancy-Tension uncertainty on redundant unit fibers~\textup{(\textbf{M1})}--\textup{(\textbf{M2})}. In the Dual Plancherel grid of Chapter~\ref{sec:ch1} (Definition~\ref{def:dual-plancherel-frame}), every parameter band $\Pi_s$ pairs symmetrically across the Cross-Hessian $M(x, \theta)$ with the observer-side spectral shells $\mathcal{Q}_r$ of the weighted data Laplacian $L_U$~\textup{(\textbf{T1})}. To complete Part~II, we now establish what intrinsic data structure gives $L_U$ well-separated multiscale shells $\mathcal{Q}_r$ and low active task rank $r_{\mathrm{task}} \ll N$---and why violating that structure collapses coherent supervision into high-frequency memorization.

\input{chapters/ch09_data_laplacians/s01_tree_like_data_dags}

%% file: chapters/ch09_data_laplacians/s01_tree_like_data_dags.tex
\subsection{Tree-Like Data DAGs}
\label{sec:data-dag-bundling}

Why do real image datasets and language corpora satisfy Axiom~\textup{(\textbf{T1})}---exhibiting well-separated multiscale shells $\mathcal{Q}_r$ and low active task rank $r_{\mathrm{task}} \ll N$---even though natural scenes recombine independent factors such as shape $\times$ color or syntax $\times$ semantics? Neither extreme graph topology fits real data: a pure rooted tree produces exact ultrametric shells yet forbids cross-branch attribute recombination, whereas a dense expander graph connects arbitrary leaves directly and collapses every multiscale spectral gap.

Natural data lives in the structured middle ground of a \emph{tree-like DAG}: a hierarchical tree skeleton perturbed by sparse diamond confluences whose Dirichlet energy stays strictly below the tree's inter-shell spectral gap. On that geometry, supervised classification acts as a zero-variation subspace restriction across near-leaf class bundles, halting Part~B feature opening at semantic cut depth $r_0$, whereas self-supervised pretraining keeps every shell open down to the leaves.

\begin{definition}[Tree-Like Data DAG and Label-Bundle Quotient Form]
\label{def:tree-like-data-dag}
Let $(H, \langle \cdot, \cdot \rangle)$ be a finite-dimensional real Hilbert space.
\begin{enumerate}[label=\textup{(\arabic*)},leftmargin=2em,itemsep=4pt]
  \item \emph{Depth-$R$ ultrametric tree skeleton:} Fix a nested filtration $V_0 \le V_1 \le \dots \le V_R = H$ with orthogonal projections $P_r := P_{V_r}$, detail shells $\mathcal{Q}_0 := P_0$ and $\mathcal{Q}_r := P_r - P_{r-1}$ ($1 \le r \le R$), and eigenvalues $0 = \lambda_0 < \lambda_1 < \dots < \lambda_R$. Set
  \begin{equation}
  L_{\mathrm{tree}} \;:=\; \sum_{r=1}^R \lambda_r \mathcal{Q}_r,
  \qquad
  \mathcal{E}_{\mathrm{tree}}(u) \;:=\; \sum_{r=1}^R \lambda_r \|\mathcal{Q}_r u\|^2.
  \end{equation}
  \item \emph{Tree-like DAG Dirichlet form:} Given $\varepsilon \ge 0$ and self-adjoint $L_{\mathrm{conf}} : H \to H$ with $0 \preceq L_{\mathrm{conf}} \preceq \varepsilon I$ and $L_{\mathrm{conf}} P_0 = 0$, set $L_{\mathrm{DAG}} := L_{\mathrm{tree}} + L_{\mathrm{conf}}$ and $\mathcal{E}_{\mathrm{conf}}(u) := \langle u, L_{\mathrm{conf}} u\rangle$:
  \begin{equation}
  \label{eq:dag-dirichlet}
  \mathcal{E}_{\mathrm{DAG}}(u) \;:=\; \langle u, L_{\mathrm{DAG}} u \rangle \;=\; \mathcal{E}_{\mathrm{tree}}(u) + \mathcal{E}_{\mathrm{conf}}(u).
  \end{equation}
  \item \emph{Label-bundle quotient form:} Given a label-bundle subspace $V_y \le H$ with orthogonal projection $Q_y := P_{V_y}$, define
  \begin{equation}
  L_y \;:=\; Q_y L_{\mathrm{DAG}} Q_y,
  \qquad
  \mathcal{E}_{|_{V_y}}(u) \;:=\; \langle u, L_y u \rangle \;=\; \langle Q_y u, L_{\mathrm{DAG}} Q_y u \rangle.
  \end{equation}
\end{enumerate}
\end{definition}

Concretely, $H = L^2(\mathcal{X}_N, p) \cong \mathbb{R}^N$. The filtration in~\textup{(1)} need not be strict; shell~$r$ is non-trivial when $\mathrm{ran}(\mathcal{Q}_r) \neq \{0\}$. In~\textup{(2)}, $L_{\mathrm{DAG}} \succeq 0$ and $L_{\mathrm{conf}} P_0 = 0$ give $0 \le \mathcal{E}_{\mathrm{conf}}(u) \le \varepsilon\,\|u - P_0 u\|^2 \le \varepsilon\,\|u\|^2$ for all $u \in H$. In~\textup{(3)}, $V_y$ consists of profiles constant on each class bundle $B_c = \pi_y^{-1}(c)$ of a label map $\pi_y : \mathcal{X}_N \to \{1, \dots, C\}$, so $\mathcal{E}_{|_{V_y}}(u) = \mathcal{E}_{\mathrm{DAG}}(u)$ for every $u \in V_y$ and $L_y|_{V_y^\perp} = 0$.

\begin{theorem}[Data-DAG Spectral-Gap Stability]
\label{thm:10-4-dag}
Under Definition~\ref{def:tree-like-data-dag}(1)--(2):
\leavevmode
\begin{enumerate}[label=\textup{(\arabic*)},leftmargin=2em,itemsep=2pt]
  \item \emph{Two-sided Rayleigh bracket:} For every shell $r \in \{0, \dots, R\}$ and every $u \in \mathrm{ran}(\mathcal{Q}_r)$,
  \begin{equation}
  \lambda_r\,\|u\|^2 \;\le\; \mathcal{E}_{\mathrm{DAG}}(u) \;\le\; (\lambda_r + \varepsilon)\,\|u\|^2.
  \end{equation}
  \item \emph{Sub-gap tunneling (tree-like regime):} For $0 \le r < R$ ($R \ge 1$), whenever $\varepsilon < \lambda_{r+1} - \lambda_r$, the perturbed upper edge satisfies $\lambda_r + \varepsilon < \lambda_{r+1}$, keeping adjacent shells strictly separated.
  \item \emph{Gap-bridging collapse converse:} For $1 \le r < R$ ($R \ge 2$) with $\mathrm{ran}(\mathcal{Q}_r), \mathrm{ran}(\mathcal{Q}_{r+1}) \neq \{0\}$ and any $\varepsilon \ge \lambda_{r+1} - \lambda_r$, the operator $L_{\mathrm{conf}} := \varepsilon \mathcal{Q}_r$ obeys Definition~\ref{def:tree-like-data-dag}\textup{(2)}, yields $\mathcal{E}_{\mathrm{DAG}}(u) \ge \lambda_{r+1}\|u\|^2$ on $\mathrm{ran}(\mathcal{Q}_r)$, and leaves $\mathcal{E}_{\mathrm{DAG}}(w) = \lambda_{r+1}\|w\|^2$ unshifted on $\mathrm{ran}(\mathcal{Q}_{r+1})$.
\end{enumerate}
\end{theorem}

Theorem~\ref{thm:10-4-dag} gives ``tree-like'' an exact spectral meaning: evaluating Rayleigh quotients directly on the fixed unperturbed shell subspaces $\mathrm{ran}(\mathcal{Q}_r)$, the bound $0 \preceq L_{\mathrm{conf}} \preceq \varepsilon I$ shifts every shell-$r$ quadratic form into $[\lambda_r, \lambda_r + \varepsilon]$. Thus sub-gap coupling ($\varepsilon < \lambda_{r+1} - \lambda_r$) lets sparse DAG confluences couple independent attributes while keeping adjacent shells separated and preserving Theorem~\ref{thm:1-3}'s Littlewood--Paley brackets, whereas gap-bridging perturbations ($\varepsilon \ge \lambda_{r+1} - \lambda_r$) collapse the hierarchy. In part~\textup{(3)}, $L_{\mathrm{conf}} = \varepsilon\mathcal{Q}_r$ contributes $\mathcal{E}_{\mathrm{conf}}(u) = \varepsilon\|\mathcal{Q}_r u\|^2$, proving tightness of the threshold $\varepsilon < \lambda_{r+1} - \lambda_r$ across self-adjoint DC-vanishing PSD perturbations; because $L_{\mathrm{conf}} P_0 = 0$ annihilates the constant mode $\mathbf{1} \in \mathrm{ran}(\mathcal{Q}_0)$, part~\textup{(3)} takes $1 \le r < R$ ($R \ge 2$), while dropping $L_{\mathrm{conf}} P_0 = 0$ extends the same identity to $r = 0$. On the four-leaf tree of the remark below ($(\lambda_0, \lambda_1, \lambda_2) = (0, 1, 2)$), $(\mathcal{Q}_1)_{12} = +\frac{1}{4} > 0$ distinguishes the abstract PSD witness $\varepsilon\mathcal{Q}_1$ from a nonnegative-edge graph Laplacian; the threshold is equally sharp within nonnegative-edge graph Laplacians via the matching $L_{\mathrm{conf}} := \frac{\varepsilon}{2}(L_{(1,4)} + L_{(2,3)})$ (with $(L_{(a,b)}u)_i := (u_a - u_b)(\delta_{ia} - \delta_{ib})$), which obeys $L_{\mathrm{conf}}\mathbf{1} = 0$ and $0 \preceq L_{\mathrm{conf}} \preceq \varepsilon I$, shifts $(1, 1, -1, -1)$ to $1 + \varepsilon$, leaves $(1, -1, -1, 1)$ at $2$, and shifts $(1, -1, 1, -1)$ to $2 + \varepsilon$, closing the spectral gap at $\varepsilon = 1 = \lambda_2 - \lambda_1$.

\begin{remark}[Multi-Factor Kronecker-Sum Band Grouping]
\label{rem:ch9-kronecker-band-grouping}
When data carry $F \ge 2$ independent semantic factors (such as shape $\times$ color or syntax $\times$ semantics) on $H = \bigotimes_{a=1}^F H^{(a)}$, each carrying a factor Laplacian $L^{(a)} = \sum_{r_a=0}^{R_a} \lambda_{r_a}^{(a)}\mathcal{Q}_{r_a}^{(a)}$ with $0 = \lambda_0^{(a)} < \lambda_1^{(a)} < \dots < \lambda_{R_a}^{(a)}$ and orthogonal shell projectors $\mathcal{Q}_{r_a}^{(a)}$, the product graph Laplacian takes the Kronecker-sum form $L_{\mathrm{prod}} := \sum_{a=1}^F I \otimes \cdots \otimes L^{(a)} \otimes \cdots \otimes I$. Its eigenvalues $\mu_{\mathbf{r}} := \sum_{a=1}^F \lambda_{r_a}^{(a)}$ across multi-indices $\mathbf{r} = (r_1, \dots, r_F)$ can cross or become degenerate across distinct combinations of factor scales. Partitioning the multi-index set into disjoint ordered bands $\mathcal{I}_0, \dots, \mathcal{I}_R$ (with $\mathcal{I}_0 = \{(0,\dots,0)\}$ and $\mu_{r,\mathrm{lo}} := \min_{\mathbf{r}\in\mathcal{I}_r}\mu_{\mathbf{r}} \le \mu_{r,\mathrm{hi}} := \max_{\mathbf{r}\in\mathcal{I}_r}\mu_{\mathbf{r}} < \mu_{r+1,\mathrm{lo}}$) groups co-degenerate or dyadic total-frequency bands into composite orthogonal shell projectors $\mathcal{Q}_r := \sum_{\mathbf{r} \in \mathcal{I}_r} \bigotimes_{a=1}^F \mathcal{Q}_{r_a}^{(a)}$ with nested filtration $V_r := \bigoplus_{r'=0}^r \mathrm{ran}(\mathcal{Q}_{r'})$. Co-degenerate grouping ($\mu_{r,\mathrm{lo}} = \mu_{r,\mathrm{hi}} =: \lambda_r$) yields $L_{\mathrm{prod}} = \sum_{r=1}^R \lambda_r\mathcal{Q}_r$ verbatim in Definition~\ref{def:tree-like-data-dag}\textup{(1)}, preserving shell separation under any self-adjoint DC-vanishing cross-factor interaction $0 \preceq L_{\mathrm{conf}} \preceq \varepsilon I$ ($\|L_{\mathrm{conf}}\|_{\mathrm{op}} \le \varepsilon < \lambda_{r+1} - \lambda_r$); dyadic grouping places intra-band spread directly inside Theorem~\ref{thm:1-3}'s two-sided band bracket $[\mu_{r,\mathrm{lo}}, \mu_{r,\mathrm{hi}}]$ (shifting to $[\mu_{r,\mathrm{lo}}, \mu_{r,\mathrm{hi}} + \varepsilon]$ under $0 \preceq L_{\mathrm{conf}} \preceq \varepsilon I$, separated whenever $\varepsilon < \mu_{r+1,\mathrm{lo}} - \mu_{r,\mathrm{hi}}$), embedding multi-factor product hierarchies directly into Definition~\ref{def:tree-like-data-dag}.
\end{remark}

In Definition~\ref{def:tree-like-data-dag}(3), $L_y := Q_y L_{\mathrm{DAG}} Q_y$ performs direct orthogonal subspace restriction onto $V_y$: profiles $u \in V_y$ retain their exact DAG energy $\mathcal{E}_{|_{V_y}}(u) = \mathcal{E}_{\mathrm{DAG}}(u)$ and identical Rayleigh quotients on $V_y$, while orthogonal within-bundle modes $w \in V_y^\perp$ lie in $\ker L_y$. In particular, for any finite penalty parameter $\gamma \ge 0$, the penalized quadratic form $E_\gamma(u) := \mathcal{E}_{\mathrm{DAG}}(u) + \gamma\|(I - Q_y)u\|^2$ agrees identically with $\mathcal{E}_{|_{V_y}}(u)$ on $V_y$.

\begin{theorem}[Quotient Dirichlet Label Bundling]
\label{thm:10-5-bundling}
Under Definition~\ref{def:tree-like-data-dag}:
\leavevmode
\begin{enumerate}[label=\textup{(\arabic*)},leftmargin=2em,itemsep=2pt]
  \item \emph{Subspace restriction identity:} The restricted operator $L_y = Q_y L_{\mathrm{DAG}} Q_y$ is self-adjoint and positive semidefinite, satisfies $\mathcal{E}_{|_{V_y}}(u) = \langle u, Q_y L_{\mathrm{DAG}} Q_y u \rangle = \mathcal{E}_{\mathrm{DAG}}(u)$ identically for every $u \in V_y$, and satisfies $L_y|_{V_y^\perp} = 0$.
  \item \emph{Coherent bundling cutoff:} For any semantic cut depth $0 \le r_0 < R$, if $\pi_y$ is subtree-aligned at depth $r_0$ ($V_y \le V_{r_0}$), then every bundled target $y \in V_y$ satisfies $\mathcal{Q}_r y = 0$ for all $r > r_0$, $\mathcal{E}_{\mathrm{tree}}(y) \le \lambda_{r_0}\|y - P_0 y\|^2$, and $\mathcal{E}_{\mathrm{DAG}}(y) \le (\lambda_{r_0} + \varepsilon)\|y - P_0 y\|^2$.
  \item \emph{Cross-branch / random-label converse:} Whenever a target $y \in H$ deposits energy $\|\mathcal{Q}_{r_1} y\|^2 \ge \delta > 0$ onto a fine shell $r_1$ ($0 \le r_0 < r_1 \le R$), one has $\mathcal{E}_{\mathrm{DAG}}(y) \ge \mathcal{E}_{\mathrm{tree}}(y) \ge \lambda_{r_1}\delta > \lambda_{r_0}\delta$, forcing fine-shell excitation.
\end{enumerate}
\end{theorem}

Theorem~\ref{thm:10-5-bundling} draws the exact spectral boundary between semantic supervision and label memorization. Subtree-aligned labels ($V_y \le V_{r_0}$, capping active task rank at $r_{\mathrm{task}} \le \dim V_{r_0} \ll N$) deposit zero energy onto every fine shell $r > r_0$ regardless of how deep the underlying DAG $R \gg r_0$ extends; randomized or cross-branch labels force $\|\mathcal{Q}_{r_1} y\|^2 \ge \delta > 0$ on $r_1 > r_0$, driving energy into the high-frequency orthogonal shells where Theorem~\ref{thm:3-5-redundant}'s fiber-variance / splitting cost applies. Concretely, instantiating $H = L^2(\mathcal{X}_N, p)$ in Theorem~\ref{thm:1-3} (Chapter~\ref{sec:ch1}) with perturbed shell band $[\lambda_{r,\mathrm{lo}}, \lambda_{r,\mathrm{hi}}] = [\lambda_r, \lambda_r + \varepsilon]$ for $r \ge 1$ transfers Theorem~\ref{thm:10-4-dag}'s DAG Rayleigh brackets directly into Littlewood--Paley frame bounds with ratio $\kappa_r = (\lambda_r + \varepsilon)/\lambda_r$. Under Theorem~\ref{thm:10-5-bundling}, the low-frequency subspace $V_{r_0}$ ($r_{\mathrm{task}} \le \dim V_{r_0}$) identifies directly with the low-frequency orthonormal task basis $U_{\mathrm{task}}$ and, when $V_y$ is the $C$-class label bundle, with Chapter~\ref{sec:antilazy-ratchet-metric}'s contrast rank $r_{\mathrm{task}} = C - 1$ and valley-contrast operator $X_{\mathrm{val}}$ (Theorem~\ref{thm:ch10-autonomous-m2-cesgd}). Table~\ref{tab:dag-laplacian-dict} summarizes the correspondence between discrete tree-like data DAGs and continuous Laplacian quotients.

\begin{table}[ht]
\centering
\small
\setlength{\tabcolsep}{6pt}
\renewcommand{\arraystretch}{1.32}
\caption{Dictionary between discrete tree-like data DAGs and continuous Dirichlet forms (Definition~\ref{def:tree-like-data-dag}, Theorems~\ref{thm:10-4-dag}--\ref{thm:10-5-bundling}).}
\label{tab:dag-laplacian-dict}
\begin{tabular}{@{}>{\raggedright\arraybackslash}p{0.24\textwidth}>{\raggedright\arraybackslash}p{0.31\textwidth}>{\raggedright\arraybackslash}p{0.38\textwidth}@{}}
\toprule
Discrete Data-DAG & Laplacian Form & Spectral Effect \\
\midrule
Tree skeleton (depth~$R$) & $V_0 \le \dots \le V_R$, $L_{\mathrm{tree}} = \sum_r \lambda_r \mathcal{Q}_r$ & Orthogonal Littlewood--Paley shells $\mathcal{Q}_r$ \\
\addlinespace[3.5pt]
Sparse DAG confluences & $\mathcal{E}_{\mathrm{DAG}} = \mathcal{E}_{\mathrm{tree}} + \mathcal{E}_{\mathrm{conf}}$ & Sub-gap coupling for $\varepsilon < \lambda_{r+1} - \lambda_r$ \\
\addlinespace[3.5pt]
Label bundling $\pi_y$ & Restriction $L_y = Q_y L_{\mathrm{DAG}} Q_y$ & Halts target energy at $r_0$ ($\mathcal{Q}_{r>r_0}y = 0$) \\
\bottomrule
\end{tabular}
\end{table}

\begin{remark}
On $H = \mathbb{R}^4$ with $V_0 = \mathrm{span}\{\mathbf{1}\}$, $V_1 = \{v \in \mathbb{R}^4 : v_1 = v_2,\; v_3 = v_4\}$, $V_2 = \mathbb{R}^4$, and tree eigenvalues $(\lambda_0, \lambda_1, \lambda_2) = (0, 1, 2)$:
\leavevmode
\begin{itemize}[leftmargin=2em,itemsep=2pt]
  \item \emph{Coherent depth-$1$ target ($y_{\mathrm{coh}} = (1, 1, -1, -1) \in V_1$):} $\mathcal{Q}_2 y_{\mathrm{coh}} = 0$ and $\mathcal{E}_{\mathrm{tree}}(y_{\mathrm{coh}}) = 4$; supervised cross-entropy halts at $V_1$, leaving $V_1^\perp$ unopened.
  \item \emph{Cross-branch XOR target ($y_{\mathrm{xor}} = (1, -1, -1, 1) \notin V_1$):} Concentrates in shell~$2$ ($\|\mathcal{Q}_2 y_{\mathrm{xor}}\|^2 = 4$, $\mathcal{E}_{\mathrm{tree}}(y_{\mathrm{xor}}) = 8$), forcing fine-shell excitation above $r_0 = 1$.
\end{itemize}
\end{remark}

\paragraph{Bibliographical notes.}
Compositional tree-like hierarchies connect Theorems~\ref{thm:10-4-dag}--\ref{thm:10-5-bundling} to hierarchical generative data models \cite{arXiv:1612.09057,arXiv:2307.02129,arXiv:2505.07067}, deep-linear saddle-to-saddle stages \cite{arXiv:1312.6120}, and Boolean staircase complexity \cite{arXiv:2202.08658,arXiv:2302.11055}. Part~III (Chapters~\ref{sec:ratchet-flow-semigroup}--\ref{sec:bilateral-bregman-chapter}) now constructs the standalone Discrete Ratchet Flow engine in pure finite-dimensional linear and convex algebra, before Part~IV (Chapters~\ref{sec:hinge-optimize}--\ref{sec:necessity-sufficiency}) unites Parts~I--III into space--time Coherent Fitting and Ratchet Enclosure.

%% file: chapters/ch10_ratchet_semigroup/index.tex
\section{Ratchet Flow}
\label{sec:ratchet-flow-semigroup}

At initialization ($t = 0$), a random weight matrix and an incoming representation are statistically independent. One gradient step later, weights and features share optimization history and probabilistic independence disappears permanently. Trying to recover independence through infinite-width limits ($m \to \infty$) or Leave-One-Out shadow trajectories discards the finite-width feedback that drives feature learning in the first place. Part~III therefore develops this finite-dimensional algebraic theory independently of neural networks and probability spaces, closing over any linear ordered field $\mathbb{F}$. Where classical equilibrium physics diagonalizes symmetric operators under the orthogonal group $O(r)$ via eigenvalues and matrix square roots, staged feature learning is inherently one-way: once a coarse feature settles, finer features build on top of it without feeding back to undo it. Causal stage ordering is encoded by lower-triangular congruence under the split solvable Borel group $B(r, \mathbb{F}) = T(r, \mathbb{F}) \ltimes U(r, \mathbb{F})$, so eliminating coarse blocks by rational $LDL^\top$ Gaussian elimination (sequential Schur heights $S_k(G)$) reads the Gram matrix in the exact order the system builds its features.

Part~III develops this finite-dimensional algebraic framework across two chapters. The present chapter (\emph{Ratchet Flow}) constructs primal--dual Ratchet states, correlation-immune adjoint annihilation, sequential Schur cocycles, and multi-axis Grassmannian alignment, culminating in the doubly shear-invariant Matrix AM--GM floor that keeps Euclidean descent open under arbitrarily large triangular shears. Chapter~\ref{sec:hyperbolic-coupled-chapter} (\emph{Cone Locking}) then couples simultaneous primal and dual updates at finite step size $\eta > 0$, establishing irreversible $(1 - s^2)$ hyperbolic contraction, two-batch holonomy saddle escape, bilateral Loewner cone retention, and exponential Bregman self-quenching.

Sequential Schur triangularization and Ratchet Flow form one indivisible mechanism: the \emph{Safe-Denominator Cascade}. Eliminating coarse modes by rational Gauss elimination cancels upstream rescalings and coarse-to-fine shears cleanly, provided the active denominator stays safely positive definite. Ratchet Flow locks each newly birthed mode positive definite and promotes it into the safe denominator of the next finer shell ($S_1(G) \to S_2(G) \to \dots \to S_r(G)$). At the top of the stack, the coherent Gram inverse $G_{L,\mathrm{coh}}(\tau)^{-1}$ cancels weight-norm products in Chapter~\ref{sec:ratchet-enclosure-chapter}. Section~\ref{sec:ratchet-metric-flow} records the exact block-Borel transformation.

\begin{example}[Running Example (Part~III): Twin-Unit Holonomy Breakout and Adjoint Cancellation]
\label{ex:part3-two-by-two-ratchet}
\textbf{(a)~Twin-unit two-batch holonomy breakout.}
Return to Section~\ref{sec:intro-jet}'s twin-unit block~\eqref{eq:intro-concrete-block} with $\sigma = \phi_+ \in \JMk{3}$, $x \in \mathbb{R}^2$, dipole readout $a_1 = +\tfrac{1}{2}$, $a_2 = -\tfrac{1}{2}$, and fixed bias $b = \tfrac{1}{4}$ (as in~\eqref{eq:intro-chain}). Start on the shared-weight fiber $w_1^{(0)} = w_2^{(0)} = (0, 0)$, where $f_{\theta_0} \equiv 0$, $p = \tfrac{1}{2}$, and binary logistic loss $\ell(f, y) = \log(1 + e^{-yf})$ equals $\log 2 \approx 0.6931$, with signed logistic residual $r_f := -y(1 + e^{yf})^{-1} = -(1 + e^f)^{-1}$ for $y = +1$. Partition the dataset into two single-point batches $\mathcal{B}_1 = \{((+1, 0), +1)\}$ and $\mathcal{B}_2 = \{((-1, 0), +1)\}$ at batch step $\eta_b = 2$:
\begin{enumerate}[label=\textup{(\roman*)},leftmargin=2.2em,itemsep=2pt,topsep=3pt]
  \item \emph{Full-batch freeze:} At $(0, 0)$, both units sit at $z = \tfrac{1}{4} > 0$ ($\bar{S}_{\mathrm{sym},\phi_+,h}(z) = 1$ for $0 < h \le \tfrac{1}{8}$) with logistic residual $r_0 = -\tfrac{1}{2}$, giving
  \[
    \bar{g}_{w_1} \;=\; \tfrac{1}{2}\bigl[\bigl(-\tfrac{1}{4}, 0\bigr) + \bigl(+\tfrac{1}{4}, 0\bigr)\bigr] \;=\; (0, 0),
    \qquad
    \bar{g}_{w_2} \;=\; \tfrac{1}{2}\bigl[\bigl(+\tfrac{1}{4}, 0\bigr) + \bigl(-\tfrac{1}{4}, 0\bigr)\bigr] \;=\; (0, 0).
  \]
  Full-batch GD and the $\eta \to 0$ ODE stay frozen at $(0, 0)$ forever.
  \item \emph{Half-epoch kink crossing ($\mathcal{B}_1$):} On $\mathcal{B}_1$, $g_{w_1} = (-\tfrac{1}{4}, 0)$ and $g_{w_2} = (+\tfrac{1}{4}, 0)$, so $\eta_b = 2$ splits the twins to $w_1^{(1/2)} = (+\tfrac{1}{2}, 0)$ and $w_2^{(1/2)} = (-\tfrac{1}{2}, 0)$.
  \item \emph{One-epoch holonomy ($\mathcal{B}_2$):} On $x = (-1, 0)$ ($0 < h \le \tfrac{1}{8}$), unit~$1$ crosses the kink ($z_1 = -\tfrac{1}{4}$, $\bar{S}_{\mathrm{sym},\phi_+,h}(z_1) = 0$) while unit~$2$ stays active ($z_2 = +\tfrac{3}{4}$, $\bar{S}_{\mathrm{sym},\phi_+,h}(z_2) = 1$), yielding
  \[
    f \;=\; -\tfrac{3}{8}, \qquad
    r_f \;=\; -\bigl(1 + e^{-3/8}\bigr)^{-1} \approx -0.5927, \qquad
    g_{w_1} \;=\; (0, 0), \qquad
    g_{w_2} \;\approx\; (-0.2963, 0).
  \]
  After $\mathcal{B}_2$, the weights reach $w_1^{(1)} = (+0.5000, 0)$ and $w_2^{(1)} \approx (+0.0927, 0)$: their split $(+0.4073, 0)$ reverses sign under $\mathcal{B}_2 \to \mathcal{B}_1$, and the mean loss drops from $\log 2 \approx 0.6931$ to $0.6649$.
\end{enumerate}

\textbf{(b)~$2 \times 2$ adjoint annihilation and the hyperbolic ratchet tooth.}
Take $m = 2$, $r = 1$, signal $H_{\mathrm{coh}} = \binom{1}{0}$, orthogonal noise $H_\perp = \binom{0}{3}$, and dual axis $V = \binom{1}{0}$. Initially, noise energy $\|H_\perp\|_2^2 = 9$ is $9\times$ signal energy $\|H_{\mathrm{coh}}\|_2^2 = 1$ ($\mathrm{SNR}_0 = \tfrac{1}{9}$), with $V^\top H_\perp = 0$ and $H_{\mathrm{coh}}^\top H_\perp = 0$. Given $W_0 = \bigl(\begin{smallmatrix} 1 & 0 \\ 0 & 1/2 \end{smallmatrix}\bigr)$ (obeying $V^\top W_0 H_\perp = 0$), apply the rank-$1$ coherent shear $W = W_0 + \alpha V H_{\mathrm{coh}}^\top = \bigl(\begin{smallmatrix} 1 + \alpha & 0 \\ 0 & 1/2 \end{smallmatrix}\bigr)$ with $\alpha = 2$:
\begin{enumerate}[label=\textup{(\arabic*)},leftmargin=2em,itemsep=2pt,topsep=3pt]
  \item \emph{Signal elevation:} $W H_{\mathrm{coh}} = (1 + \alpha)\binom{1}{0} = \binom{3}{0}$, raising signal energy $9\times$ from $1$ to $9$.
  \item \emph{Noise annihilation:} $(V H_{\mathrm{coh}}^\top) H_\perp = 0$ identically, so $W H_\perp = W_0 H_\perp = \binom{0}{3/2}$ and noise energy shrinks from $9$ to $\tfrac{9}{4}$, untouched by the shear.
  \item \emph{Resulting SNR:} $\mathrm{SNR}_1 = \frac{9}{9/4} = 4$, a $36\times$ jump flipping $9\times$ noise dominance into $4\times$ signal dominance in one matrix product without independence or cavity trajectories.
\end{enumerate}
To preview the hyperbolic ratchet tooth (Chapter~\ref{sec:hyperbolic-coupled-chapter}), iterate $s_{t+1} = s_t + \gamma(1 - s_t^2)$ on $[0, 1)$ at $\gamma = \tfrac{1}{2}$ starting from $s_0 = 0$:
\[
  s_1 = \tfrac{1}{2} = 0.500, \qquad
  s_2 = \tfrac{7}{8} = 0.875, \qquad
  s_3 = \tfrac{127}{128} \approx 0.9922.
\]
Here $1 - s_t^2 > 0$ enforces strict monotonicity $s_0 < s_1 < s_2 < s_3 < 1$ with zero overshoot. At $\gamma = \tfrac{1}{2}$, the identity $1 - s_{t+1} = \tfrac{1}{2}(1 - s_t)^2$ contracts the defect $1 - s_t$ super-geometrically: $1 \to \tfrac{1}{2} \to \tfrac{1}{8} \to \tfrac{1}{128}$ ($1 \to 0.500 \to 0.125 \to 0.0078$).
\end{example}

\input{chapters/ch10_ratchet_semigroup/s01_why_signal_elevates_without_denoising}
\input{chapters/ch10_ratchet_semigroup/s02_ratchet_states_semigroupoid_closure}
\input{chapters/ch10_ratchet_semigroup/s03_block_schur_and_cocycle}
\input{chapters/ch11_grassmannian_matrix_amgm/index}

%% file: chapters/ch10_ratchet_semigroup/s01_why_signal_elevates_without_denoising.tex
\subsection{Signal Elevation Without Denoising}
\label{sec:ratchet-intuition}

Part~I resolved rank-drop singularities and nonsmooth kinks through discrete Jet Geometry.
Part~II then separated coherent low-frequency task structure from noise via observer-side
Data Laplacians and localized discrete-jet wavelets. Yet any multi-step or multi-stage
system moving past its initial state meets a third barrier: the \emph{Third Wall}
of $t \ge 1$ and $\ell \ge 2$ statistical correlation. At initialization ($t = 0$) or
across a single transition ($\ell = 1$), incoming states and linear operators may be
independent. Once states and operators co-evolve under shared history ($t \ge 1$ or
$\ell \ge 2$), random-matrix independence collapses completely. Step-wise independence,
frozen earlier stages, and infinite-width cavity Leave-One-Out shadow trajectories all fail
once genuine feedback coupling takes hold.

How can coherent signal emerge cleanly out of uncleaned scatter when correlation forbids
filtering the scatter away first? Naive intuition expects noise to shrink before signal
stands out. At unstructured initialization, almost all energy sits in perpendicular
dispersion $H_\perp$, while the rank-$r$ coherent frame $H_{\mathrm{coh}}$ is tiny
(Figure~\ref{fig:mv-ratchet}). Irreversible \emph{mean elevation} does not wait for
explicit shrinkage or noise diffusion to contract $H_\perp$. Instead, lower-triangular
coherent transitions expand the coherent Gram determinant $\det G_{\mathrm{coh}}$
($G_{\mathrm{coh}} := H_{\mathrm{coh}}^\top H_{\mathrm{coh}}$) via their diagonal gains
($\rho > 1$, scaling $\det G_{\mathrm{coh}}$ by at least $\rho^r$), while pure
unit-diagonal off-diagonal Borel shears leave $\det G_{\mathrm{coh}}$ untouched. Provided
perpendicular dispersion stays within $\mathcal{E}_\perp(S_2) \le \beta\,\mathcal{E}_\perp(S_1)$
with $\beta < \rho^r$---even when absolute dispersion grows ($\beta \ge 1$)---the ratio
$\mathcal{E}_\perp / \det G_{\mathrm{coh}}$ collapses geometrically. Meanwhile,
shear-free Schur quotients peel away the Euclidean angle tilt induced by coarse-to-fine
shearing and anisotropic coarse stretching.

Keeping dispersion bounded does not by itself stop correlated linear maps $W_0$ from
mixing $H_{1,\perp}$ back into the coherent channel. To dissolve statistical correlation
without probabilistic assumptions, Ratchet Flow replaces stochastic independence with pure
matrix associativity. Every state pairs a primal split $H = H_{\mathrm{coh}} + H_\perp$
with a dual sensitivity frame $V$ obeying exact dual annihilation $V^\top H_\perp = 0$.
Across any transition carrying a linear reference map $W_0$ with dual pullback
$V_1 = W_0^\top V_2$, transpose associativity kills transported dispersion identically:
$V_2^\top(W_0 H_{1,\perp}) = (W_0^\top V_2)^\top H_{1,\perp} = V_1^\top H_{1,\perp} = 0$.
This identity holds regardless of statistical correlation between $W_0$ and $H_{1,\perp}$.
Any rank-$r$ coherent shear $U_{\mathrm{coh}} Q^\top$ anchored off $H_{1,\perp}$
($Q^\top H_{1,\perp} = 0$) leaves that cancellation untouched.

Equally decisive is keeping every transition strictly finite and discrete. Spatial
propagation ($\ell \mapsto \ell + 1$) and temporal updates ($t \mapsto t + 1$) are both
discrete linear or bilinear transitions on primal--dual matrix states across heterogeneous
dimensions $m_1 \to m_2$. They therefore compose directly within one shared algebraic framework across varying hidden dimensions $(m_0, r) \to (m_1, r) \to (m_2, r)$. Passing to the
continuous-time limit ($\eta \to 0$) shatters that shared type by collapsing time into an
infinitesimal Lie derivative $\frac{d}{dt}$ while spatial depth stays discrete. Dividing
by $\eta$ also erases the $O(\eta^2)$ mechanisms, including $(1 - s^2)$ hyperbolic
contractions and two-step holonomy escape, that make the transition an irreversible
ratchet. We now formalize primal--dual ratchet states and adjoint annihilation (Section~\ref{sec:ratchet-metric-flow}), establish block Schur transfer and compositional closure (Section~\ref{sec:ch10-schur-cocycle}), lift both to multi-axis Grassmannian bundles and Matrix AM--GM floors (Sections~\ref{sec:rays-to-subspaces-intuition}--\ref{sec:matrix-amgm-cones}), and lock coupled trajectories in Chapter~\ref{sec:hyperbolic-coupled-chapter}.

%% file: chapters/ch10_ratchet_semigroup/s02_ratchet_states_semigroupoid_closure.tex
\subsection{Ratchet States and Composition}
\label{sec:ratchet-metric-flow}
\label{sec:hinge-jet-unification}

\begin{figure}[ht]
\centering
\resizebox{\textwidth}{!}{\input{figures/fig13_ratchet_flow_and_2jet.tex}}
\caption{Intrinsic geometry of Discrete Ratchet Flow. \textbf{(a)}~Anisotropic coarse stretch tilts the Euclidean angle $\cos_{\mathrm{Eucl}}(c_\ell, s_\ell)$, whereas parallelogram area $\|c_\ell \wedge s_\ell\|_2 = \sqrt{\det G_\ell} = \|c_\ell\|_2\sqrt{S_{\mathrm{fine},\ell}}$ and orthogonal Schur height $\sqrt{S_{\mathrm{fine},\ell}}$ cancel triangular shear $\beta$ to all orders (Lemma~\ref{lem:ch10-block-schur-transfer} and Corollary~\ref{cor:ch10-low-rank-specializations}). \textbf{(b)}~Symmetric $1$-jet secant $\bar{S}_{\mathrm{sym},\sigma,h}(z) = \frac{\sigma(z+h)-\sigma(z-h)}{2h}$ of Supporting Lemma~\ref{prop:ch10-universal-twojet-and-primal-dual}\textup{(1)} (at $a = z$, $b = h$, plotted at $h = 0.75$; Appendix~\ref{app:proofs}), instantiated in Part~IV: smooth $\tanh \in \JMk{2}$ forms a localized even pulse decaying in both tails, whereas $\phi_+ \in \JMk{3}$ vanishes for $z \le -h$, ramps linearly across $[-h, +h]$, and equals $1$ for $z \ge +h$.}
\label{fig:ratchet-flow-2jet}
\end{figure}
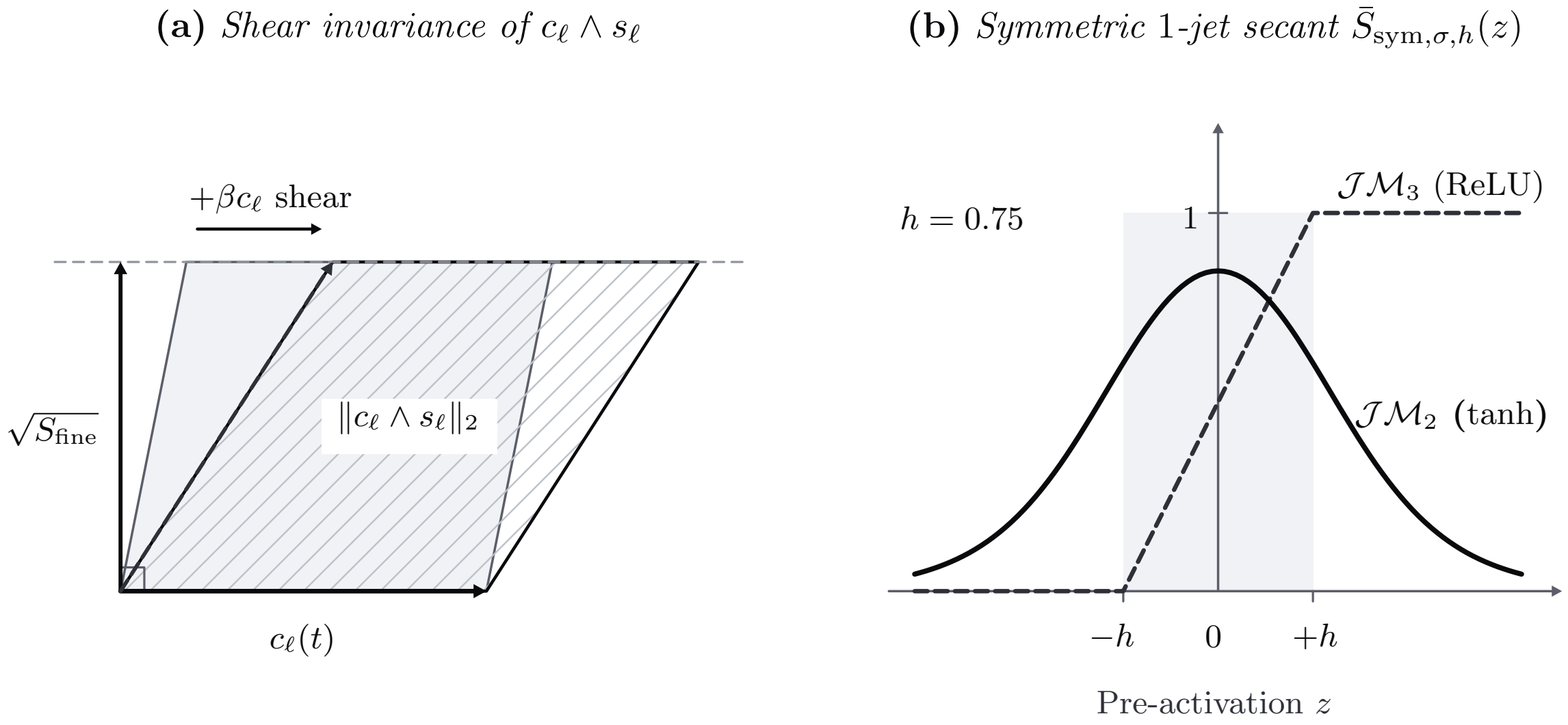

Consider a rank-$r$ coherent frame $H_{\mathrm{coh}} \in \mathbb{R}^{m \times r}$, illustrated in Figure~\ref{fig:ratchet-flow-2jet}(a) by the rank-$2$ specialization $H_{\mathrm{coh}} = [c, s] \in \mathbb{R}^{m \times 2}$ with coarse column $c$ and finer column $s$. Measuring evolving frames in a static Euclidean basis creates an immediate optical distortion. Whenever $c$ stretches anisotropically while shearing into $s$, its pre-existing $O(m^{-1/2})$ inner product tilts $|\cos_{\mathrm{Eucl}}(c, s)|$ toward $1$ even while orthogonal fine volume expands. In rank $r \ge 2$, naive symmetric Loewner monotonicity $(I + K)P(I + K) \succeq P$ also fails whenever $P, K \succeq 0$ do not commute. We bypass matrix square-root non-commutativity using lower-triangular Borel congruences, variational Schur complements $S_F(G)$, and sequential Schur heights $S_k(G)$. At rank $r = 2$, projecting out coarse alignment isolates the orthogonal fine energy $S_{\mathrm{fine}}(G) = \min_{u \in \mathbb{R}} \|u c + s\|_2^2 = \det G / g_{CC}$, while relative dominance $G_2 \succeq_{\mathrm{rel}} \rho\,G_1$ certifies congruence bounds directly.

A second structural barrier is preserving signal--dispersion separation under arbitrary correlated linear maps. We must maintain this separation without probabilistic independence or auxiliary shadow trajectories. A ratchet state therefore pairs a primal split $H = H_{\mathrm{coh}} + H_\perp$ and dispersion envelope $\mathcal{E}_\perp$ with a dual frame $V$ anchored by $V^\top H_\perp = 0$. Transpose associativity pulls $V$ cleanly across correlated carriers $W_0$ and, via the flag-pullback subspace $\widetilde{\mathcal{S}}_{\ell,\mathrm{coh}}$, across sheared multi-stage chains.

\begin{definition}[Sequential Schur Heights]
\label{def:ch10-sequential-schur}
Let $G \in \mathrm{Sym}_+^r$ be symmetric positive definite (so $\det G > 0$), with quadratic form $Q_G(z) := z^\top G z$ ($z \in \mathbb{R}^r$). For $\rho \ge 0$, define the \emph{relative Loewner preorder} by
\[
  G_2 \;\succeq_{\mathrm{rel}}\; \rho\,G_1
  \;\iff\;
  \forall z \in \mathbb{R}^r,\;\; \rho\,Q_{G_1}(z) \le Q_{G_2}(z)
  \qquad (\text{equivalently } G_2 - \rho\,G_1 \succeq 0).
\]
Writing the leading $k \times k$ principal submatrix as $G_{[1:k]} = \bigl(\begin{smallmatrix} G_{[1:k-1]} & b_k \\ b_k^\top & g_{kk} \end{smallmatrix}\bigr)$, define the \emph{sequential Schur heights} $S_1(G), \dots, S_r(G) > 0$ by $S_1(G) := g_{11}$ and
\[
  S_k(G)
  \;:=\; \frac{\det G_{[1:k]}}{\det G_{[1:k-1]}}
  \;=\; g_{kk} - b_k^\top G_{[1:k-1]}^{-1} b_k
  \;=\; \min_{u \in \mathbb{R}^{k-1}} (u^\top, 1)\, G_{[1:k]} \begin{pmatrix} u \\ 1 \end{pmatrix}
  \qquad (k = 2, \dots, r).
\]
For any gain tuple $(\rho_1, \dots, \rho_r) \in \mathbb{R}_{>0}^r$, define \emph{sequential Schur-quotient dominance} by
\[
  G_2 \;\succeq_{\mathrm{Schur}}\; (\rho_1, \dots, \rho_r)\, G_1
  \;\iff\;
  \forall\,k \in [r],\;\; S_k(G_2) \;\ge\; \rho_k\, S_k(G_1).
\]
\end{definition}

Telescoping the leading minors gives $\det G = \prod_{k=1}^r S_k(G)$ immediately. Because the heights $(S_1(G), \dots, S_r(G))$ are built from the nested principal blocks $G_{[1:k]}$, they are invariants of the ordered coordinate flag $F_1 \subset F_2 \subset \dots \subset F_r$ ($F_k := \mathrm{span}\{e_1, \dots, e_k\}$) aligned with the coarse-to-fine columns of $H_{\mathrm{coh}}$. Unordered column swaps alter individual heights while preserving their product $\det G$.

This flag nesting realizes the \emph{Safe-Denominator Cascade} of this chapter. Under a coarse-to-fine column update $[C, F] \mapsto [C A_C,\, C M_{CF} + F A_F]$ with invertible $A_C$ (inducing Section~\ref{sec:ch10-schur-cocycle}'s lower-triangular Gram congruence $G' = A G A^\top$ via $A_{CC} = A_C^\top$, $A_{FF} = A_F^\top$, and $L_{FC} = M_{CF}^\top$), the block-Schur quotient
\[
  S_{F|C}(G') \;:=\; G'_{FF} - G'_{FC}(G'_{CC})^{-1} G'_{CF} \;=\; A_F^\top S_{F|C}(G)\,A_F
\]
(abbreviated $S_F(G)$ in Section~\ref{sec:ch10-schur-cocycle}) cancels every upstream Dinh rescaling $A_C$ and lower-triangular Borel shear $M_{CF} = L_{FC}^\top$ without inverting singular kernels, provided $G_{CC} \succ 0$ stays bounded away from degeneracy. Once a newly birthed fine mode opens $S_{F|C} \succ 0$, Ratchet Flow locks it positive-definite and promotes it into the safe Schur denominator $G_{[1:k]}$ of the next finer shell ($S_1(G) \to S_2(G) \to \dots \to S_r(G)$). At the top of the stack, $G_{L,\mathrm{coh}}(\tau)^{-1}$ cancels weight-norm products in Chapter~\ref{sec:ratchet-enclosure-chapter}.

Sequential Schur heights also yield a \emph{rational closed-form Loewner floor} for every $M \in \mathrm{Sym}_+^r$ ($r \ge 1$, $\det M > 0$, $\mathrm{tr}\,M > 0$). First, the rational $LDL^\top$ decomposition $M = L_0 D L_0^\top = \sum_{k=1}^r S_k(M)\,\ell_{0,k}\ell_{0,k}^\top$ with unit lower-triangular $L_0 = [\ell_{0,1}, \dots, \ell_{0,r}]$ and Cauchy--Schwarz give $v^\top M v \le (\mathrm{tr}\,M)\|v\|_2^2$, so $(\mathrm{tr}\,M)^{-1} M \preceq I_r$. Now fix any nonzero $w \in \mathbb{R}^r$, extend $w$ to a basis of $\mathbb{R}^r$, and run unnormalized Gram--Schmidt to form $U = [u_1, \dots, u_r]$ with $u_1 = w$ and $U^\top U = \mathrm{diag}(d_1, \dots, d_r)$ ($d_k = \|u_k\|_2^2 > 0$). Applying Definition~\ref{def:ch10-sequential-schur} to $\widetilde{M} := U^\top (\mathrm{tr}\,M)^{-1} M U$ yields $S_1(\widetilde{M}) = (\mathrm{tr}\,M)^{-1} w^\top M w$ and $0 < S_k(\widetilde{M}) \le \widetilde{m}_{kk} \le d_k$ for every $k \ge 2$. Multiplying the $r$ heights gives $(\prod_{k=1}^r d_k)(\mathrm{tr}\,M)^{-r}\det M = \det\widetilde{M} \le (\mathrm{tr}\,M)^{-1}(w^\top M w)\prod_{k=2}^r d_k$, and cancelling $\prod_{k=2}^r d_k > 0$ yields
\[
  M \;\succeq\; \frac{\det M}{(\mathrm{tr}\,M)^{r-1}}\,I_r.
\]
This bound uses only the four field operations ($+, -, \times, \div$) and replaces non-constructive Weierstrass unit-sphere compactness arguments with an explicit rational constant. Yet placing $(\mathrm{tr}\,M)^{r-1}$ in the denominator exposes a sharp vulnerability under triangular Borel shears, as Remark~\ref{rem:ch10-dinh-gauge} and Section~\ref{sec:matrix-amgm-cones} make explicit.

This rational closure explains why the sequential Schur heights $S_k(G) =\allowbreak \Delta_k(G)/\Delta_{k-1}(G)$ and polynomial Matrix AM--GM inequality $(\tr(AB))^r \ge\allowbreak r^r \det A\,\det B$ of Lemma~\ref{lem:app-rational-schur-calculus} close over \emph{any ordered field $\mathbb{F}$}, even $\mathbb{Q}$, without eigenvalues or square roots. Hierarchical coarse-to-fine interference acts through the lower-triangular unipotent radical $U(r, \mathbb{F})$ of the \emph{split solvable Borel group} $B(r, \mathbb{F}) =\allowbreak T(r, \mathbb{F}) \ltimes\allowbreak U(r, \mathbb{F})$ rather than the orthogonal group $O(r)$. The $LDL^\top$ Gaussian pivots $S_k(G)$ are its exact relative invariants, furnishing direct rational sum-of-squares positivity certificates.

\begin{definition}[Primal--Dual Ratchet State and Morphism]
\label{def:ratchet-metric-flow}
Fix rank $r \ge 1$ and ambient dimensions $m, m_1, m_2 \ge r$.
\begin{enumerate}[label=\textup{(\arabic*)},leftmargin=2em,itemsep=2pt]
  \item \emph{Ratchet state:} A state $S = (H_{\mathrm{coh}}, H_\perp, V, \mathcal{E}_\perp) \in \mathrm{RatchetState}(m, r)$ consists of matrices $H_{\mathrm{coh}}, H_\perp, V \in \mathbb{R}^{m \times r}$, with $H := H_{\mathrm{coh}} + H_\perp$, and a scalar $\mathcal{E}_\perp \ge 0$. It obeys $G_{\mathrm{coh}}(S) := H_{\mathrm{coh}}^\top H_{\mathrm{coh}} \succ 0$, exact dual annihilation $V^\top H_\perp = 0_{r \times r}$, and $\|H_\perp\|_F^2 \le \mathcal{E}_\perp$.
  \item \emph{Ratchet morphism:} Between states $S_i \in \mathrm{RatchetState}(m_i, r)$ ($i = 1, 2$), a morphism $\mathcal{F} = (W_0, (\rho_1, \dots, \rho_r), \beta) : S_1 \to S_2$ carries $W_0 \in \mathbb{R}^{m_2 \times m_1}$, gains $(\rho_1, \dots, \rho_r) \in \mathbb{R}_{>0}^r$, and $\beta \ge 0$. It obeys dual pullback $V_1 = W_0^\top V_2$, Schur elevation $G_{\mathrm{coh}}(S_2) \succeq_{\mathrm{Schur}}\allowbreak (\rho_1, \dots, \rho_r)\,G_{\mathrm{coh}}(S_1)$, and $\mathcal{E}_\perp(S_2) \le \beta\,\mathcal{E}_\perp(S_1)$.
\end{enumerate}
In the isotropic case $\rho_1 = \dots = \rho_r = \rho > 0$, we use the scalar shorthand $\mathcal{F} = (W_0, \rho, \beta)$.
\end{definition}

Here $H_{\mathrm{coh}}$ is the \emph{coherent signal frame}, $H_\perp$ is the \emph{residual dispersion matrix}, $V$ is the \emph{dual sensitivity frame}, $\mathcal{E}_\perp$ is the \emph{dispersion envelope}, and $W_0$ is a linearized or secant reference carrier. Exact annihilation $V^\top H_\perp = 0_{r \times r}$ forces $V^\top H = V^\top H_{\mathrm{coh}}$. By Lemma~\ref{lem:ch10-block-schur-transfer}\textup{(3)}, relative Loewner elevation $G_{\mathrm{coh}}(S_2) \succeq_{\mathrm{rel}} \rho\,G_{\mathrm{coh}}(S_1)$ always implies isotropic Schur elevation $G_{\mathrm{coh}}(S_2) \succeq_{\mathrm{Schur}} (\rho, \dots, \rho)\,G_{\mathrm{coh}}(S_1)$.

To treat multi-stage propagation across sheared linear operators, consider a finite chain of stages $j = \ell, \dots, L$. Each stage carries a baseline operator $W_{0,j} \in \mathbb{R}^{m_{j+1}\times m_j}$, shear factors $U_j \in \mathbb{R}^{m_{j+1}\times k_j}$ and $Q_j \in \mathbb{R}^{m_j\times k_j}$ with heterogeneous shear rank $k_j \ge 0$, and sheared map $W_j := W_{0,j} + U_j Q_j^\top$. Dual frames pull back along the baseline carriers via $V_j := W_{0,j}^\top V_{j+1}$ from $V_{L+1} \in \mathbb{R}^{m_{L+1}\times r}$, with empty products equal to the identity. Define the \emph{flag-pullback subspace} $\widetilde{\mathcal{S}}_{\ell,\mathrm{coh}} \subseteq \mathbb{R}^{m_\ell}$ by
\[
  \widetilde{\mathcal{S}}_{\ell,\mathrm{coh}}
  \;:=\; \mathrm{span}\Bigl(\mathrm{col}(V_\ell) \cup \mathrm{col}(Q_\ell)
  \cup \bigcup_{k=\ell}^{L-1} (W_{0,k}\cdots W_{0,\ell})^\top \mathrm{col}(Q_{k+1})\Bigr).
\]
Its dimension obeys $\dim \widetilde{\mathcal{S}}_{\ell,\mathrm{coh}} \le r + \sum_{j=\ell}^L k_j$, specializing to $(L - \ell + 2)r$ when $k_j = r$. Setting $\widetilde{\mathcal{S}}_{L+1,\mathrm{coh}} := \mathrm{col}(V_{L+1})$, this family obeys the backward flag recursion
\[
  \widetilde{\mathcal{S}}_{j,\mathrm{coh}}
  \;=\; \mathrm{span}\bigl(\mathrm{col}(Q_j) \cup W_{0,j}^\top \widetilde{\mathcal{S}}_{j+1,\mathrm{coh}}\bigr)
  \qquad (j = \ell, \dots, L).
\]

\begin{theorem}[Correlation-Immune Adjoint and Flag-Pullback Annihilation]
\label{thm:ch10-adjoint-annihilation}
Under Definition~\ref{def:ratchet-metric-flow}, with zero probabilistic independence between operators and dispersion:
\begin{enumerate}[label=\textup{(\arabic*)},leftmargin=2em,itemsep=2pt]
  \item \emph{Single-stage adjoint annihilation:} Every morphism $\mathcal{F} = (W_0, (\rho_1, \dots, \rho_r), \beta) : S_1 \to S_2$ satisfies $V_2^\top (W_0 H_{1,\perp}) = 0_{r \times r}$.
  \item \emph{Macroscopic coherent-shear invariance:} Let $W = W_0 + U_{\mathrm{coh}} Q^\top$ with $U_{\mathrm{coh}} \in \mathbb{R}^{m_2 \times k}$ and $Q \in \mathbb{R}^{m_1 \times k}$ ($k \ge 0$) of arbitrary norm $\|U_{\mathrm{coh}}\|_F$. If $Q^\top H_{1,\perp} = 0_{k \times r}$, then $(U_{\mathrm{coh}} Q^\top) H_{1,\perp} = 0$ and $V_2^\top\bigl(W(H_{1,\mathrm{coh}} + H_{1,\perp})\bigr) = V_2^\top(W H_{1,\mathrm{coh}})$.
  \item \emph{Multi-stage flag-pullback zero-leak closure:} Along any sheared chain $W_j = W_{0,j} + U_j Q_j^\top$ ($j = \ell, \dots, L$) with arbitrary $\|U_j\|_{\mathrm{op}}$, every step obeys $W_j v = W_{0,j} v \in \widetilde{\mathcal{S}}_{j+1,\mathrm{coh}}^\perp$ for all $v \in \widetilde{\mathcal{S}}_{j,\mathrm{coh}}^\perp$. Consequently, every $H_{\ell,\perp} \in \mathbb{R}^{m_\ell \times r}$ with columns in $\widetilde{\mathcal{S}}_{\ell,\mathrm{coh}}^\perp$ satisfies $V_{L+1}^\top (W_L \cdots W_\ell) H_{\ell,\perp} = 0_{r \times r}$.
\end{enumerate}
\end{theorem}

Setting $U_j = 0$ recovers bare-carrier closure $V_{L+1}^\top(W_{0,L}\cdots W_{0,\ell}) H_{\ell,\perp} = 0_{r \times r}$. Theorem~\ref{thm:ch10-adjoint-annihilation} holds identically for every linear or finite-scale secant chain carrying arbitrary-norm coherent shears $U_j Q_j^\top$; in nonlinear stacks (Chapter~\ref{sec:antilazy-ratchet-metric}), the secant pullback obeys this exact zero-leak law while only off-flag Carry enters $\Delta_{\mathrm{res}}$. Without pulling back downstream frames $Q_{k+1}$ into $\widetilde{\mathcal{S}}_{\ell,\mathrm{coh}}$, cross-terms such as $(V_{\ell+2}^\top U_{\ell+1})(Q_{\ell+1}^\top W_{0,\ell} H_{\ell,\perp})$ survive in the telescoping expansion (Appendix~\ref{app:proofs}) and enter the residual defect budget $\Delta_{\mathrm{res}}$ of Chapter~\ref{sec:antilazy-ratchet-metric}.

\begin{example}[Two-by-Two Non-Flag Leak Witness]
\label{ex:ch10-nonflag-leak}
Take $L = 2$, $\ell = 1$, $r = 1$, $k_1 = 0$, and $k_2 = 1$ with baseline carriers $W_{0,1} = W_{0,2} = I_2$ and $V_3 = e_1$ (hence $V_2 = V_1 = e_1$). Set $U_1 = 0$, $Q_1 = 0$, $U_2 = e_1$, $Q_2 = e_2$, and $H_{1,\perp} = e_2$. Then $H_{1,\perp}$ obeys both stage-$1$ orthogonality conditions $V_1^\top H_{1,\perp} = 0$ and $Q_1^\top H_{1,\perp} = 0$, yet $W_{0,1}^\top Q_2 = e_2 \notin \mathrm{span}\{e_1\}$ yields
\[
  V_3^\top W_2 W_1 H_{1,\perp} \;=\; e_1^\top (I_2 + e_1 e_2^\top) e_2 \;=\; 1 \;\neq\; 0.
\]
Pulling back downstream shear frames $Q_{k+1}$ into $\widetilde{\mathcal{S}}_{\ell,\mathrm{coh}}$ is therefore strictly necessary for zero-leak closure.
\end{example}

%% file: figures/fig13_ratchet_flow_and_2jet.tex
\begingroup
\linespread{1.0}\selectfont\normalfont\normalsize
\setlength{\unitlength}{1pt}%
\setlength{\parindent}{0pt}%
\definecolor{ink}{rgb}{0.04,0.04,0.05}%
\definecolor{slate}{rgb}{0.18,0.19,0.22}%
\definecolor{muted}{rgb}{0.24,0.25,0.28}%
\providecommand{\partsc}[1]{}\renewcommand{\partsc}[1]{{\small\color{slate}P{\scriptsize\kern0.05em A\kern0.05em R\kern0.05em T}~#1}}%
\providecommand{\partch}[1]{}\renewcommand{\partch}[1]{{\scalebox{0.90}{\small\itshape\color{slate} #1}}}%
\providecommand{\partnm}[1]{}\renewcommand{\partnm}[1]{{\small\bfseries\color{ink} #1}}%
\providecommand{\ptitle}[2]{}\renewcommand{\ptitle}[2]{{\small\textbf{(#1)}\ \textit{#2}}}%
\providecommand{\flbl}[1]{}\renewcommand{\flbl}[1]{{\small #1}}%
\providecommand{\fbf}[1]{}\renewcommand{\fbf}[1]{{\small\bfseries #1}}%
\providecommand{\fit}[1]{}\renewcommand{\fit}[1]{{\scalebox{0.90}{\small\itshape\color{slate} #1}}}%
\providecommand{\axlbl}[1]{}\renewcommand{\axlbl}[1]{{\footnotesize\color{slate} #1}}%
\providecommand{\fsm}[1]{}\renewcommand{\fsm}[1]{{\footnotesize #1}}%
\providecommand{\fsmbf}[1]{}\renewcommand{\fsmbf}[1]{{\footnotesize\bfseries #1}}%
\vbox to 214.00bp{\hbox to 456.00bp{\color{ink}%
  \begin{picture}(456.00,214.00)(0,0)%
    \put(0,0){\includegraphics[width=456.00bp,height=214.00bp]{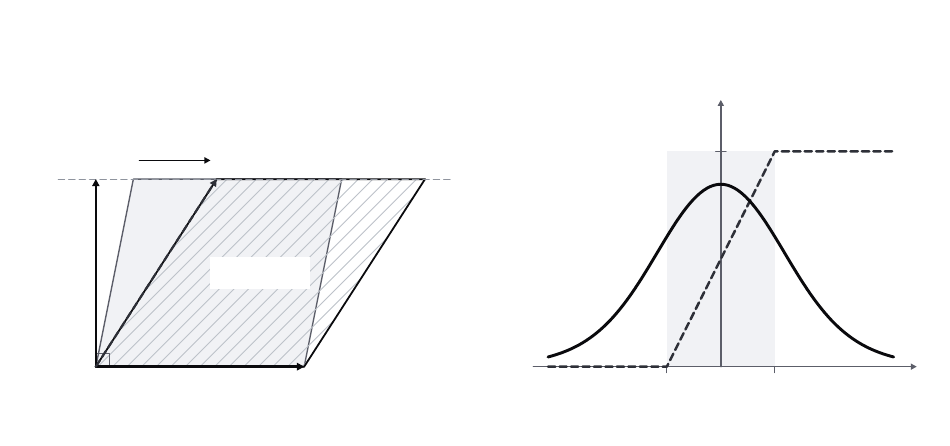}}%
    \put(17.00,190.00){\parbox{210.00bp}{\centering \ptitle{a}{Shear invariance of $c_\ell \wedge s_\ell$}}}
    \put(65.00,143.00){\parbox{112.00bp}{\raggedright \fsm{$+\beta c_\ell$ shear}}}
    \put(-2.00,80.00){\parbox{42.00bp}{\raggedleft \fsmbf{$\sqrt{S_{\mathrm{fine}}}$}}}
    \put(95.00,83.00){\parbox{60.00bp}{\centering \fsm{$\|c_\ell \wedge s_\ell\|_2$}}}
    \put(63.00,22.00){\parbox{66.00bp}{\centering \fsm{$c_\ell(t)$}}}
    \put(239.00,190.00){\parbox{214.00bp}{\centering \ptitle{b}{Symmetric $1$-jet secant $\bar{S}_{\mathrm{sym},\sigma,h}(z)$}}}
    \put(260.00,137.89){\parbox{58.00bp}{\raggedright \fsm{$h = 0.75$}}}
    \put(326.00,137.89){\parbox{16.00bp}{\raggedleft \fsm{$1$}}}
    \put(384.71,83.49){\parbox{78.00bp}{\raggedright \fsmbf{$\mathcal{JM}_2$ ($\tanh$)}}}
    \put(379.92,146.39){\parbox{82.00bp}{\raggedright \fsm{$\mathcal{JM}_3$ ($\mathrm{ReLU}$)}}}
    \put(303.08,23.00){\parbox{30.00bp}{\centering \fsm{$-h$}}}
    \put(339.00,23.00){\parbox{14.00bp}{\centering \fsm{$0$}}}
    \put(358.92,23.00){\parbox{30.00bp}{\centering \fsm{$+h$}}}
    \put(271.00,5.00){\parbox{150.00bp}{\centering \axlbl{Pre-activation $z$}}}%
  \end{picture}\hss}\vss}%
\endgroup

%% file: chapters/ch10_ratchet_semigroup/s03_block_schur_and_cocycle.tex
\subsection{Block Schur Transfer and Cocycle Compounding}
\label{sec:ch10-schur-cocycle}

We now pass from adjoint annihilation to coherent metric elevation under lower-triangular Borel shears. Intuitively, whenever a coarse signal frame stretches faster than a finer frame and shears a coarse component into it, raw Euclidean angles collapse even while the genuine fine volume expands. The block Schur complement $S_F(G)$ strips out that coarse shadow: at rank~$2$, $S_{\mathrm{fine}}(G) = \min_{u \in \mathbb{R}} \|u c + s\|_2^2$ measures the exact squared signal height orthogonal to $c$, so every coarse rescaling and coarse-to-fine shear is absorbed automatically into the minimizing coefficient $u$. Likewise, checking full-matrix dominance normally tempts one to whiten $G_1$ via irrational spectral roots; instead, the unit lower-triangular factorization $G_1 = L_0 D L_0^\top$ uses only rational Gauss elimination, keeping the effective squared shear $\beta_{\mathrm{eff}}^2$ completely rational with zero square roots.

For any symmetric block partition $r = r_C + r_F$ ($r_C, r_F \ge 1$; empty-block conventions when $r_C = 0$ or $r_F = 0$), write
\[
  G \;=\; \begin{pmatrix} G_{CC} & G_{CF} \\ G_{FC} & G_{FF} \end{pmatrix}
  \qquad (G_{FC} = G_{CF}^\top,\;\; G_{CC} \succ 0,\;\; G_{FF}^\top = G_{FF}),
\]
and define its \emph{fine Schur complement} $S_F(G) := G_{FF} - G_{FC} G_{CC}^{-1} G_{CF} \in \mathrm{Sym}^{r_F}$ together with the unit lower-triangular factor $L_G := \bigl(\begin{smallmatrix} I_{r_C} & 0 \\ G_{FC} G_{CC}^{-1} & I_{r_F} \end{smallmatrix}\bigr)$. At rank $r = 2$ ($r_C = r_F = 1$), writing $G = \bigl(\begin{smallmatrix} g_{CC} & g_{CF} \\ g_{CF} & g_{FF} \end{smallmatrix}\bigr)$ with $g_{CC} > 0$, $\det G := g_{CC} g_{FF} - g_{CF}^2$, and $Q_G(u, v) = g_{CC} u^2 + 2 g_{CF} u v + g_{FF} v^2$, this specializes to the \emph{Schur fine quotient}
\[
  S_{\mathrm{fine}}(G) \;:=\; \frac{\det G}{g_{CC}} \;=\; \min_{u \in \mathbb{R}} Q_G(u, 1) \;=\; Q_G\!\left(-\frac{g_{CF}}{g_{CC}}, 1\right).
\]
For $H_{\mathrm{coh}} = [c, s] \in \mathbb{R}^{m \times 2}$, this equals $\min_{u \in \mathbb{R}} \|u c + s\|_2^2$, the squared fine height orthogonal to $c$.

Consider a coherent Gram pushforward
\begin{equation}
  G_2 \;=\; A\,G_1\,A^\top \;+\; E,
  \label{eq:discrete-ratchet-metric-flow}
\end{equation}
where $G_1 \succ 0$, $\bar{G} := A G_1 A^\top$, $A \in \mathbb{R}^{r \times r}$ is block lower-triangular $A = \bigl(\begin{smallmatrix} A_{CC} & 0 \\ L_{FC} & A_{FF} \end{smallmatrix}\bigr)$ (matching column right-action $[C, F] \mapsto [C A_C,\, C M_{CF} + F A_F]$ via $A_{CC} = A_C^\top$, $A_{FF} = A_F^\top$, and $L_{FC} = M_{CF}^\top$, or elementwise lower-triangular with $A_{ij} = 0$ for $i < j$), and $E \in \mathrm{Sym}^r$ is a symmetric defect. At rank $r = 2$, any column pushforward of $C = [c, s] \in \mathbb{R}^{m \times 2}$ to $C' = [c', s']$,
\begin{equation}
  [c',\, s']
  \;=\;
  [c,\, s]
  \begin{pmatrix} 1 + \alpha_C & \beta \\ 0 & 1 + \gamma_F \end{pmatrix}
  \;+\;
  [r_C,\, r_F],
  \label{eq:contrast-column-pushforward}
\end{equation}
induces~\eqref{eq:discrete-ratchet-metric-flow} on $G(C') = (C')^\top C'$ with $A = \bigl(\begin{smallmatrix} 1 + \alpha_C & 0 \\ \beta & 1 + \gamma_F \end{smallmatrix}\bigr)$ and $E = G(C') - A G(C) A^\top$. Right-multiplication by $A^\top$ shears $c$ into $s$ without feeding $s$ back into $c$, placing $\beta$ strictly below the diagonal of $A$. Minimizing $\|u c' + s'\|_2^2$ over $u$ then absorbs both $1 + \alpha_C$ and $\beta c$ automatically. From the square-root-free unit-lower-triangular rational Schur factorization $G_1 = L_0 D L_0^\top$ ($L_0$ unit lower-triangular, $D = \mathrm{diag}(S_1(G_1), S_2(G_1))$), the lower-triangular matrix $\widetilde{A}_0 := L_0^{-1} A L_0 = \bigl(\begin{smallmatrix} 1 + \alpha_C & 0 \\ (L_0^{-1} A L_0)_{21} & 1 + \gamma_F \end{smallmatrix}\bigr)$ defines the purely rational squared effective shear $\beta_{\mathrm{eff}}^2 := \frac{S_1(G_1)}{S_2(G_1)}\bigl((L_0^{-1} A L_0)_{21}\bigr)^2$ with zero matrix square roots.

\begin{lemma}[Block Variational Schur Transfer]
\label{lem:ch10-block-schur-transfer}
For any symmetric block partition $r = r_C + r_F$ and metrics $G, G_1, G_2 \in \mathrm{Sym}^r$:
\begin{enumerate}[label=\textup{(\arabic*)},leftmargin=2em,itemsep=2pt]
  \item \emph{Variational Schur characterization:} If $G_{CC} \succ 0$, then $G = L_G\,\mathrm{diag}(G_{CC}, S_F(G))\,L_G^\top$, $\det G = \det G_{CC}\det S_F(G)$, $G \succ 0 \iff (G_{CC} \succ 0 \text{ and } S_F(G) \succ 0)$, and for all $v \in \mathbb{R}^{r_F}$,
  \[
    v^\top S_F(G) v \;=\; \min_{w \in \mathbb{R}^{r_C}} \begin{pmatrix} w \\ v \end{pmatrix}^\top G \begin{pmatrix} w \\ v \end{pmatrix}.
  \]
  \item \emph{Shear-adapted Schur transfer:} For $G_1 \succ 0$, invertible $A_{CC}, A_{FF}$, and $|u^\top E u| \le \varepsilon\,u^\top \bar{G} u$ ($\forall\,u \in \mathbb{R}^r$, $\varepsilon \in [0, 1)$), the metric $G_2 = \bar{G} + E \succ 0$ obeys
  \[
    G_{2,CC} \;\succeq_{\mathrm{rel}}\; (1 - \varepsilon)\,A_{CC} G_{1,CC} A_{CC}^\top,
    \qquad
    S_F(G_2) \;\succeq_{\mathrm{rel}}\; (1 - \varepsilon)\,A_{FF} S_F(G_1) A_{FF}^\top.
  \]
  \item \emph{Sequential Schur dominance and rank-$2$ threshold:} For $G_1 \succ 0$:
  \begin{enumerate}[label=\textup{(\alph*)},leftmargin=1.8em,itemsep=2pt,topsep=2pt]
    \item \emph{Sequential Schur dominance:} For elementwise lower-triangular $L$ ($L_{kk} \neq 0$), $S_k(L G_1 L^\top) = L_{kk}^2 S_k(G_1)$ ($\forall\,k \in [r]$). Under~\eqref{eq:discrete-ratchet-metric-flow} with elementwise lower-triangular $A$ ($A_{kk} > 0$) and $|u^\top E u| \le \varepsilon\,u^\top \bar{G} u$ ($\forall\,u \in \mathbb{R}^r$, $\varepsilon \in [0, 1)$), $G_2 \succeq_{\mathrm{Schur}} \bigl((1-\varepsilon)A_{11}^2, \dots, (1-\varepsilon)A_{rr}^2\bigr)\,G_1$.
    \item \emph{Rank-$2$ Loewner threshold:} At $r = 2$, $A G_1 A^\top \succ \rho\,G_1$ ($\rho > 0$) holds if and only if $(1 + \alpha_C)^2 > \rho$, $(1 + \gamma_F)^2 > \rho$, and
    \[
      \rho\,\beta_{\mathrm{eff}}^2 \;<\; \bigl((1 + \alpha_C)^2 - \rho\bigr)\bigl((1 + \gamma_F)^2 - \rho\bigr).
    \]
  \end{enumerate}
\end{enumerate}
\end{lemma}

The minimum in~\textup{(1)} is attained at $w_* = -G_{CC}^{-1} G_{CF} v$, so $G_2 \succeq_{\mathrm{rel}} \rho\,G_1$ ($\rho \ge 0$, $G_{1,CC}, G_{2,CC} \succ 0$) immediately implies $G_{2,CC} \succeq_{\mathrm{rel}} \rho\,G_{1,CC}$ and $S_F(G_2) \succeq_{\mathrm{rel}} \rho\,S_F(G_1)$. In~\textup{(2)}, the unperturbed pushforward $\bar{G}$ obeys $\bar{G}_{CC} = A_{CC} G_{1,CC} A_{CC}^\top \succ 0$, $S_F(\bar{G}) = A_{FF} S_F(G_1) A_{FF}^\top$, and $\det\bar{G} = (\det A_{CC})^2(\det A_{FF})^2\det G_1$ independently of $L_{FC} = M_{CF}^\top$, while the defect bound gives $(1 - \varepsilon)\bar{G} \preceq_{\mathrm{rel}} G_2 \preceq_{\mathrm{rel}} (1 + \varepsilon)\bar{G}$. In~\textup{(3a)}, unit-diagonal $L_{kk} = 1$ leaves every $S_k(G_1)$ invariant, and $G_2 \succeq_{\mathrm{rel}} \rho\,G_1$ ($\rho > 0$) implies $G_2 \succeq_{\mathrm{Schur}} (\rho, \dots, \rho)\,G_1$.

These block bounds compose transitively across arbitrary finite chains mixing Borel shears, anisotropic scalings, and shear-adapted defects. Whenever $A_{CC} G_{1,CC} A_{CC}^\top \succeq_{\mathrm{rel}} \rho_C G_{1,CC}$ and $A_{FF} S_F(G_1) A_{FF}^\top \succeq_{\mathrm{rel}} \rho_F S_F(G_1)$ ($\rho_C, \rho_F > 0$), Lemma~\ref{lem:ch10-block-schur-transfer}\textup{(2)} yields $G_{2,CC} \succeq_{\mathrm{rel}} \rho_C(1 - \varepsilon) G_{1,CC}$, $S_F(G_2) \succeq_{\mathrm{rel}} \rho_F(1 - \varepsilon) S_F(G_1)$, and $\det G_2 \ge (\rho_C(1 - \varepsilon))^{r_C}(\rho_F(1 - \varepsilon))^{r_F}\det G_1$; a concrete $(r_C, r_F) = (2, 1)$ plug-in verification appears after Lemma~\ref{thm:ch10-schur-active-coercivity} in Appendix~\ref{app:supporting-lemmas-part3} (and Section~\ref{app:ratchet-flow-proofs}). In the isotropic Loewner case where $A G_1 A^\top \succeq_{\mathrm{rel}} (1 + \alpha) G_1$ and $|u^\top E u| \le \varepsilon\,u^\top G_1 u$ with $\rho := 1 + \alpha - \varepsilon > 0$,~\eqref{eq:discrete-ratchet-metric-flow} gives $G_2 \succeq_{\mathrm{rel}} \rho\,G_1 \succ 0$ and $G_2 \succeq_{\mathrm{Schur}} (\rho, \dots, \rho)\,G_1$. At $\rho = 1$, the rank-$2$ threshold reduces to $|1 + \alpha_C| > 1$, $|1 + \gamma_F| > 1$, and $\beta_{\mathrm{eff}}^2 < ((1 + \alpha_C)^2 - 1)((1 + \gamma_F)^2 - 1)$ (proofs in Appendix~\ref{app:proofs}).

For part~\textup{(2)} of Theorem~\ref{prop:ch10-ratchet-metric-algebra}, consider an $N$-morphism chain $S_0 \to S_1 \to \cdots \to S_N$ with step data $\bigl((\rho_{t,1}, \dots, \rho_{t,r}), \beta_t\bigr)$ ($0 \le t < N$).

\begin{theorem}[Ratchet Compositional Closure and Dispersion Dilution]
\label{prop:ch10-ratchet-metric-algebra}
Under Definitions~\ref{def:ch10-sequential-schur}--\ref{def:ratchet-metric-flow}, for every fixed rank $r \ge 1$:
\begin{enumerate}[label=\textup{(\arabic*)},leftmargin=2em,itemsep=2pt]
  \item \emph{Compositional closure:} Every $S \in \mathrm{RatchetState}(m, r)$ admits $\mathrm{id}_S =\allowbreak (I_m,\allowbreak (1, \dots, 1),\allowbreak 1)$, and composing $\mathcal{F}_{12} : S_1 \to S_2$ with $\mathcal{F}_{23} : S_2 \to S_3$ yields $(W_{23} W_{12},\allowbreak (\rho_k^{(23)}\rho_k^{(12)})_{k=1}^r,\allowbreak \beta_{12}\beta_{23})$. Morphisms with $\rho_k > 0$ form a small category under directed composition of Ratchet morphisms across varying hidden dimensions $(m_0, r) \to (m_1, r) \to (m_2, r)$; those with $\rho_k > 1$ or $\prod_{k=1}^r \rho_k > 1$ remain closed under directed composition without identities.
  \item \emph{Multiplicative compounding and dispersion dilution:} Along any chain as above, for every $k \in [r]$,
  \begin{equation}
    \begin{aligned}
      S_k(G_{\mathrm{coh}}(S_N)) &\;\ge\; \Bigl(\prod_{t=0}^{N-1} \rho_{t,k}\Bigr) S_k(G_{\mathrm{coh}}(S_0)), \\
      \det G_{\mathrm{coh}}(S_N) &\;\ge\; \Bigl(\prod_{t=0}^{N-1}\prod_{k=1}^r \rho_{t,k}\Bigr) \det G_{\mathrm{coh}}(S_0), \\
      \frac{\mathcal{E}_\perp(S_N)}{\det G_{\mathrm{coh}}(S_N)} &\;\le\; \Bigl(\prod_{t=0}^{N-1} \frac{\beta_t}{\prod_{k=1}^r \rho_{t,k}}\Bigr)\frac{\mathcal{E}_\perp(S_0)}{\det G_{\mathrm{coh}}(S_0)}.
    \end{aligned}
    \label{eq:ratchet-metric-induction}
  \end{equation}
\end{enumerate}
\end{theorem}

Hence $\mathcal{E}_\perp(S_N)/\det G_{\mathrm{coh}}(S_N)$ contracts whenever $\beta_t < \prod_{k=1}^r \rho_{t,k}$, even when $\beta_t \ge 1$. Equation~\eqref{eq:ratchet-metric-induction} formalizes irreversible mean elevation without prior denoising: coherent $r$-plane volume growth $\prod_{k=1}^r \rho_{t,k} > \beta_t$ collapses the relative scatter ratio geometrically even as absolute dispersion grows. In the isotropic case $\rho_{t,1} = \dots = \rho_{t,r} = \rho_t$, the factors simplify to $\prod_{t=0}^{N-1} \rho_t^r$ and $\prod_{t=0}^{N-1} \beta_t/\rho_t^r$ (strict isotropic compositional cone $\rho > 1$; proofs in Appendix~\ref{app:proofs}).

\begin{corollary}[Low-Rank Specializations]
\label{cor:ch10-low-rank-specializations}
Specializing Lemma~\ref{lem:ch10-block-schur-transfer} and Theorem~\ref{prop:ch10-ratchet-metric-algebra} to ranks $r = 2$ and $r = 1$ gives:
\begin{enumerate}[label=\textup{(\arabic*)},leftmargin=2em,itemsep=2pt]
  \item \emph{Rank-$2$ exterior bivector area:} For every $c, s \in \mathbb{R}^m$,
  \[
    \det G(c, s) \;=\; \|c\|_2^2\|s\|_2^2 - \langle c, s\rangle^2 \;=\; \frac{1}{2}\sum_{i,j=1}^m (c_i s_j - c_j s_i)^2 \;=\; \|c \wedge s\|_2^2.
  \]
  \item \emph{Rank-$2$ shear cancellation:} Under $(c', s') = \bigl((1 + \alpha)c,\, \beta c + (1 + \gamma)s\bigr)$ with $c \neq 0$ and $1 + \alpha \neq 0$, $G' = G(c', s')$ satisfies
  \[
    \begin{aligned}
      \det G' &\;=\; (1 + \alpha)^2(1 + \gamma)^2 \det G,
      \qquad
      S_1(G') \;=\; (1 + \alpha)^2 S_1(G), \\
      S_2(G') &\;=\; S_{\mathrm{fine}}(G') \;=\; (1 + \gamma)^2 S_{\mathrm{fine}}(G).
    \end{aligned}
  \]
  \item \emph{$N$-step $r = 2$ cocycle compounding:} Along $G(t + 1) = G_c(t) + E(t)$ ($0 \le t < N$) with $G(0) \succ 0$, $G_c(t) \succeq_{\mathrm{rel}} \alpha_t G(t)$, and $|Q_{E(t)}(u, v)| \le \varepsilon_t Q_{G(t)}(u, v)$ ($\rho_t := \alpha_t - \varepsilon_t > 0$), one has $G(N) \succ 0$ and
  \[
    S_{\mathrm{fine}}(G(N))
    \;\ge\; \Bigl(\prod_{t=0}^{N-1}\rho_t\Bigr) S_{\mathrm{fine}}(G(0)),
    \qquad
    \det G(N) \;\ge\; \Bigl(\prod_{t=0}^{N-1}\rho_t^2\Bigr)\det G(0).
  \]
  \item \emph{Rank-$1$ scalar energy ratio ($P/C$):} If $C(0) > 0$, $C(t + 1) \ge (1 + \alpha_t) C(t)$ with $1 + \alpha_t \in (0, 1 + \alpha_{\max}]$, $P(t) \ge 0$, $P(t + 1) \le (1 + \beta_t) P(t)$ ($1 + \beta_t \ge 0$), and $\alpha_t - \beta_t \ge \delta \ge 0$, then
  \[
    \frac{P(N)}{C(N)} \;\le\; \Bigl(1 - \frac{\delta}{1 + \alpha_{\max}}\Bigr)^{\!N}\frac{P(0)}{C(0)}.
  \]
\end{enumerate}
\end{corollary}

Part~\textup{(2)} leaves $S_1(G')$ and $\det G'$ independent of $\beta$, and $S_{\mathrm{fine}}(G')$ independent of both $\alpha$ and $\beta$. In~\textup{(3)}, $G_c(t), E(t) \in \mathrm{Sym}_2(\mathbb{R})$ with $|Q_{E(t)}(u, v)| \le \varepsilon_t Q_{G(t)}(u, v)$ for all $(u, v) \in \mathbb{R}^2$, and the determinant bound is equivalent to $\log\det G(N) - \log\det G(0) \ge 2\sum_{t=0}^{N-1}\log\rho_t$; in~\textup{(4)}, the contraction holds even when $\beta_t > 0$ allows absolute residual energy $P(t)$ to grow. Once a transition across a singular boundary ($\operatorname{rank} G(0) = 1$, $S_{\mathrm{fine}}(G(0)) = 0$) enters the open cone $G(t_0) \succ 0$ via second-order Metric Birth (Section~\ref{sec:coupling}), multiplicative elevation compounds automatically via~\eqref{eq:ratchet-metric-induction} and Corollary~\ref{cor:ch10-low-rank-specializations}\textup{(4)}.

\begin{remark}[Shear Distortion and Loewner Failure]
\label{rem:ch10-shear-worked}
Start from orthonormal $c = (1, 0)^\top$ and $s = (0, 1)^\top$ ($G = I_2$, $\det G = 1$, $S_{\mathrm{fine}}(G) = 1$, $\cos_{\mathrm{Eucl}}(c, s) = 0$). Applying coarse stretch $1 + \alpha = 3$, fine growth $1 + \gamma = 2$, and shear $\beta = -1.4$ maps $(c', s') = ((3, 0)^\top, (-1.4, 2.0)^\top)$. In Euclidean coordinates, $\cos_{\mathrm{Eucl}}(c', s') = -4.2 / (3\sqrt{5.96}) \approx -0.573$. Yet $G' = \bigl(\begin{smallmatrix} 9 & -4.2 \\ -4.2 & 5.96 \end{smallmatrix}\bigr)$ has exterior area $\det G' = 9(5.96) - (-4.2)^2 = 36 = 3^2 \cdot 2^2$ and fine quotient $S_{\mathrm{fine}}(G') = 36 / 9 = 4 = (1 + \gamma)^2 S_{\mathrm{fine}}(G)$, untouched by $\beta$ and $\alpha$.

Relative quadratic-form dominance $G_2 \succeq_{\mathrm{rel}} \rho\,G_1$ is equivalent to symmetric Loewner dominance $G_2 - \rho\,G_1 \succeq 0$ and fails across three basic regimes:
\begin{enumerate}[label=\textup{(\roman*)},leftmargin=2.2em,itemsep=2pt,topsep=3pt]
  \item \textbf{Non-commuting PSD conjugation:} Non-commuting PSD matrices break $(I + K)P(I + K) \succeq P$: for $P = \mathrm{diag}(1, 0)$ and $K = \tfrac{1}{2}\bigl(\begin{smallmatrix} 1 & -1 \\ -1 & 1 \end{smallmatrix}\bigr) \succeq 0$, testing $z = (1, 2)^\top$ gives $z^\top\bigl((I + K)P(I + K) - P\bigr)z = -\tfrac{3}{4} < 0$.
  \item \textbf{Pure unit-diagonal block shear:} Any nonzero shear $A = \bigl(\begin{smallmatrix} I_{r_C} & 0 \\ L_{FC} & I_{r_F} \end{smallmatrix}\bigr)$ ($L_{FC} \neq 0$) breaks $A I_r A^\top \succeq_{\mathrm{rel}} I_r$ along $(-L_{FC}^\top e_i, e_i)$ where row~$i$ of $L_{FC}$ is nonzero.
  \item \textbf{Anisotropic diagonal stretch:} For $A = \mathrm{diag}(3, 1.05)$ on $G_1 = \bigl(\begin{smallmatrix} 1 & 0.9 \\ 0.9 & 1 \end{smallmatrix}\bigr)$, testing $z = (-1, 3)^\top$ gives $z^\top(A G_1 A^\top - G_1)z = -2.6875 < 0$ and $z^\top(A G_1 A^\top - 1.05^2 G_1)z = -3.159 < 0$.
\end{enumerate}
Sequential Schur heights bypass all three obstructions: pure Borel shears leave every $S_k(G)$ invariant, and any lower-triangular $A$ with $A_{kk}^2 \ge \rho_k$ ($\rho_k > 0$) obeys $S_k(A G_1 A^\top) = A_{kk}^2 S_k(G_1) \ge \rho_k S_k(G_1)$. In~\textup{(iii)}, this gives $S_1(G_2)/S_1(G_1) = 9$ and $S_2(G_2)/S_2(G_1) = 1.05^2$ (derivations in Appendix~\ref{app:proofs}).
\end{remark}

\begin{remark}[Dinh Rescaling Gauge Invariance and the $r = 2$ Denominator-Cliff Obstruction]
\label{rem:ch10-dinh-gauge}
Diagonal neuron-wise rescalings $(V, H) \mapsto (D^{-1}V, D H)$ ($D = \mathrm{diag}(d_1, \dots, d_n) \in \mathrm{GL}_n(\mathbb{R})$) distort Euclidean norms $\|V\|_F$ and $\|H\|_F$ arbitrarily without changing the network function. Because cross-layer pairing cancels $D$ identically via $(D^{-1}V)^\top (D H) = V^\top H$, the pairing determinant $\det(V^\top H)$ is strictly invariant under all such rescalings. An explicit $r = 2$ witness nonetheless shows why single-matrix Schur determinant invariance alone does not suffice for Euclidean descent. Start from orthonormal columns $H = [e_1, e_2]$ ($G = I_2$) and apply the unit-diagonal Borel shear $H \mapsto H' = [e_1,\, e_2 + m e_1]$ ($m \in \mathbb{R}$), producing $G' = (H')^\top H' = \bigl(\begin{smallmatrix} 1 & m \\ m & 1 + m^2 \end{smallmatrix}\bigr)$. Both sequential Schur heights remain $S_1(G') = S_2(G') = 1$ and $\det G' = 1$ stays strictly invariant, yet $\tr G' = 2 + m^2$ inflates quadratically, collapsing Section~\ref{sec:ratchet-metric-flow}'s single-matrix rational Loewner floor to
\[
  \frac{\det G'}{\tr G'} \;=\; \frac{1}{2 + m^2} \;\longrightarrow\; 0
\]
as $|m|$ grows. Eliminating $\tr G'$ from the denominator across simultaneous primal and dual multi-axis shears is the immediate task of Sections~\ref{sec:rays-to-subspaces-intuition}--\ref{sec:matrix-amgm-cones}.
\end{remark}

%% file: chapters/ch11_grassmannian_matrix_amgm/index.tex
\input{chapters/ch11_grassmannian_matrix_amgm/s01_from_rays_to_subspaces_intuition}
\input{chapters/ch11_grassmannian_matrix_amgm/s02_grassmannian_alignment_indefinite_balance}
\input{chapters/ch11_grassmannian_matrix_amgm/s03_matrix_amgm_two_zone_cones}

%% file: chapters/ch11_grassmannian_matrix_amgm/s01_from_rays_to_subspaces_intuition.tex
\subsection{From Single Rays to Multi-Axis Subspaces}
\label{sec:grassmannian-matrix-amgm}
\label{sec:grassmannian-bregman}
\label{sec:rays-to-subspaces-intuition}

When a network separates $r \ge 2$ class contrasts or feature directions at once, its true state is an $r$-dimensional subspace paired with a dual $r$-plane rather than a list of isolated vectors. On a minimal rank-2 frame ($m \ge 3$, orthonormal $e_1, e_2, e_3 \in \mathbb{R}^m$), three exact gauge-quotient invariants strip away coordinate illusions that mislead single-vector diagnostics.

First, softmax logits act only through class differences, so projecting $W := [c_1, c_2, u_0]^\top$ onto an orthonormal zero-sum basis $Q_\perp \in \mathbb{R}^{3 \times 2}$ ($Q_\perp^\top\mathbf{1} = 0$) cancels any shared common-mode drift $u_0 := K e_3$ ($K \gg 1$) automatically. In raw Euclidean coordinates, $c_1 := u_0 + e_1$ and $c_2 := u_0 + e_2$ have cosine $K^2/(K^2 + 1)$ ($100/101$ at $K = 10$) and look nearly collinear, whereas centering reveals the clean orthogonal contrast frame $C_\perp := W^\top Q_\perp = \bigl[\tfrac{e_1 - e_2}{\sqrt{2}},\, \tfrac{e_1 + e_2}{\sqrt{6}}\bigr]$ with $C_\perp^\top C_\perp = \mathrm{diag}(1, \tfrac{1}{3})$. Second, because linear readout layers care only about the span of an $m \times r$ frame, measuring alignment through the determinantal Grassmannian ratio $\rho_{\mathrm{align}}(V, C) := (\det(V^\top C))^2 / (\det(V^\top V)\det(C^\top C)) \in [0, 1]$ cancels every internal change of basis $(V R_V, C R_C)$ ($R_V, R_C \in \mathrm{GL}_r(\mathbb{R})$) automatically, whereas column-wise cosines jump to $\sqrt{300/301}$ under an innocuous shear $R_C = \bigl(\begin{smallmatrix} 1 & 10 \\ 0 & 1 \end{smallmatrix}\bigr)$ that leaves $\mathrm{col}(C_\perp)$ unchanged. Third, tracking $\det G$ alongside radial kurtosis damping ensures that all $r$ directions open together, whereas raw trace growth ($\tr\mathrm{diag}(100, 0) = 100$) cannot tell whether $r - 1$ axes have collapsed.

%% file: chapters/ch11_grassmannian_matrix_amgm/s02_grassmannian_alignment_indefinite_balance.tex
\subsection{Grassmannian Alignment}
\label{sec:ratchet-grassmannian}

Across chain length $L \ge 2$, uniform rescaling by $\lambda \neq 0$ scales the forward frame as $\lambda^\ell C_\ell$ and the dual pullback as $\lambda^{L+1-\ell} V_\ell$: $G_\ell = C_\ell^\top C_\ell$ ($\deg 2\ell$) and $D_\ell = V_\ell^\top V_\ell$ ($\deg 2(L + 1 - \ell)$) rescale asymmetrically, whereas their pairing $F_\ell = V_\ell^\top C_\ell$ remains homogeneously balanced of degree $L + 1$ at every cut $\ell \in [L]$. We set $\rho_{\mathrm{align}}(V, H) := 0$ whenever $\det(V^\top V)\det(H^\top H) = 0$, and write $G_{\le k}$ for the $k \times k$ leading principal submatrix of $G$.

\begin{definition}[Rank-$r$ Gram Bundle and Grassmannian Alignment]
\label{def:ch14-grassmannian-bundle}
Fix $C \ge 2$, rank $r \ge 1$, width $m \ge 1$, chain length $L \ge 1$, and $Q_\perp \in \mathbb{R}^{C \times r}$ with $Q_\perp^\top\mathbf{1} = 0$, $Q_\perp^\top Q_\perp = I_r$ ($r = C - 1$).
\begin{enumerate}[label=\textup{(\arabic*)},leftmargin=2em,itemsep=1pt]
  \item \emph{Centering and common mode:} For $W \in \mathbb{R}^{C \times m}$, set $R_{\mathrm{unif}} := I_C - \frac{1}{C}\mathbf{1}\mathbf{1}^\top$ and $v_{\mathrm{cm}}(W) := \frac{1}{\sqrt{C}} W^\top \mathbf{1}$.
  \item \emph{Contrast Gram bundle:} For $C_\ell \in \mathbb{R}^{m \times r}$ ($0 \le \ell \le L$) and $V_\ell \in \mathbb{R}^{m \times r}$ ($1 \le \ell \le L$), set $G_\ell := C_\ell^\top C_\ell$, $D_\ell := V_\ell^\top V_\ell$, $F_\ell := V_\ell^\top C_\ell$, and $\mathcal{A}_\ell := \det F_\ell$.
  \item \emph{Grassmannian alignment:} For $V, H \in \mathbb{R}^{m \times r}$, set $\rho_{\mathrm{align}}(V, H) := \frac{(\det(V^\top H))^2}{\det(V^\top V)\det(H^\top H)} \in [0, 1]$.
  \item \emph{Fourth-moment participation:} For $z \in \mathbb{R}^m \setminus \{0\}$, set $\mathrm{IPR}_4(z) := \frac{m\sum_{j=1}^m z_j^4}{(\sum_{j=1}^m z_j^2)^2} \in [1, m]$.
\end{enumerate}
\end{definition}

\begin{figure}[ht]
\centering
\resizebox{0.98\textwidth}{!}{\input{figures/fig21_schur_safe_denominator.tex}}
\caption{Borel-shear invariance and safe-denominator traversal: \textbf{(a)}~a coarse-to-fine Borel shear $s \mapsto s + u c$ collapses the raw vector angle $\theta$ while leaving the orthogonal Schur height $\sqrt{S_{F|C}(G)}$ strictly invariant; \textbf{(b)}~the safe-denominator cascade tracks $S_{VV}(t) \sim c_2^2 t^2$ smoothly through $t = 0$ into $t \ge t_{\mathrm{birth}}$, avoiding the $G_F^{-1} \sim t^{-2}$ blow-up.}
\label{fig:schur-safe-denominator}
\end{figure}
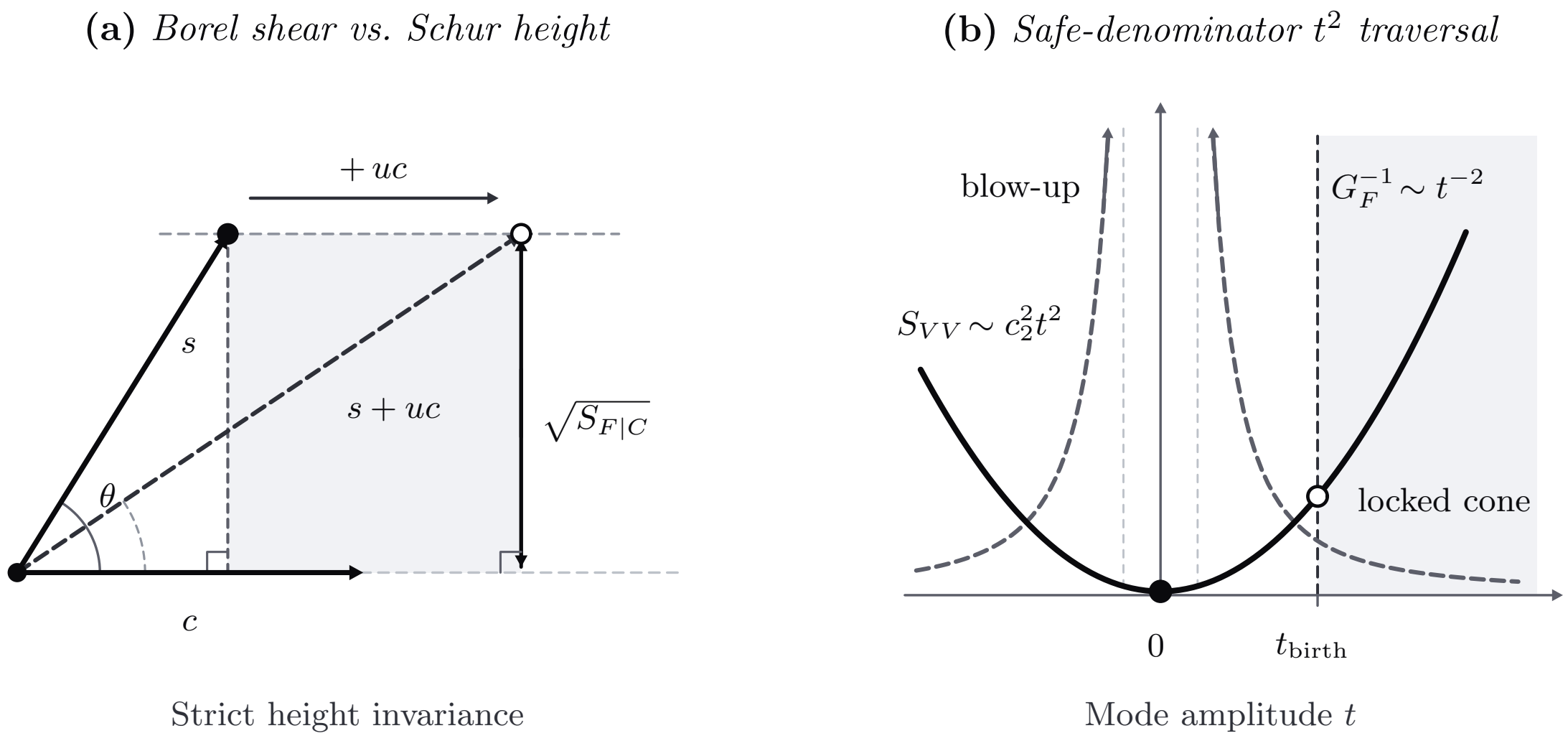

\begin{theorem}[Grassmannian Cocycle and Alignment]
\label{prop:ch10-general-dim-ratchet-and-pinching}
Under Definition~\ref{def:ch14-grassmannian-bundle}, across $r = C - 1 \ge 1$, $m \ge 1$, and $L \ge 1$:
\leavevmode
\begin{enumerate}[label=\textup{(\arabic*)},leftmargin=2.2em,itemsep=1pt]
  \item \emph{Contrast projection:} Zero-sum updates preserve $v_{\mathrm{cm}}(W^+) = v_{\mathrm{cm}}(W)$, and $Q_\perp^\top R_{\mathrm{unif}} H = Q_\perp^\top H$ for all $H \in \mathbb{R}^{C \times m}$.
  \item \emph{Schur quotients and telescoping:} \textup{(a)}~For $G \succ 0$ and lower-triangular $A \in \mathbb{R}^{r \times r}$ ($A_{ii} = 1 + \gamma_i \neq 0$), $G' := A G A^\top$ obeys $\frac{\det G'_{\le k+1}}{\det G'_{\le k}} = (1 + \gamma_{k+1})^2\frac{\det G_{\le k+1}}{\det G_{\le k}}$ ($1 \le k < r$); \textup{(b)}~if $G(0) \succ 0$ and $G(t+1) \succeq_{\mathrm{rel}} \rho_t G(t)$ ($\rho_t > 0$, $0 \le t < N$), then $\det G(N) \ge \bigl(\prod_{t=0}^{N-1}\rho_t^r\bigr)\det G(0)$.
  \item \emph{Three-way gauge invariance:} \textup{(a)}~Strictly lower-triangular Borel shears preserve every sequential Schur quotient $S_k(G)$ (Figure~\ref{fig:schur-safe-denominator}); \textup{(b)}~$\rho_{\mathrm{align}}(V, H)$ is invariant under $(V R_1, H R_2)$ ($R_1, R_2 \in \mathrm{GL}_r(\mathbb{R})$) and $(\lambda V, \lambda^{-1} H)$ ($\lambda \neq 0$); \textup{(c)}~diagonal Dinh rescalings $(D^{-1} V, D H)$ ($D \in \mathrm{GL}_m(\mathbb{R})$ diagonal) preserve $\det(V^\top H)$.
\end{enumerate}
\end{theorem}

%% file: figures/fig21_schur_safe_denominator.tex
\begingroup
\linespread{1.0}\selectfont\normalfont\normalsize
\setlength{\unitlength}{1pt}%
\setlength{\parindent}{0pt}%
\definecolor{ink}{rgb}{0.04,0.04,0.05}%
\definecolor{slate}{rgb}{0.18,0.19,0.22}%
\definecolor{muted}{rgb}{0.24,0.25,0.28}%
\providecommand{\partsc}[1]{}\renewcommand{\partsc}[1]{{\small\color{slate}P{\scriptsize\kern0.05em A\kern0.05em R\kern0.05em T}~#1}}%
\providecommand{\partch}[1]{}\renewcommand{\partch}[1]{{\scalebox{0.90}{\small\itshape\color{slate} #1}}}%
\providecommand{\partnm}[1]{}\renewcommand{\partnm}[1]{{\small\bfseries\color{ink} #1}}%
\providecommand{\ptitle}[2]{}\renewcommand{\ptitle}[2]{{\small\textbf{(#1)}\ \textit{#2}}}%
\providecommand{\flbl}[1]{}\renewcommand{\flbl}[1]{{\small #1}}%
\providecommand{\fbf}[1]{}\renewcommand{\fbf}[1]{{\small\bfseries #1}}%
\providecommand{\fit}[1]{}\renewcommand{\fit}[1]{{\scalebox{0.90}{\small\itshape\color{slate} #1}}}%
\providecommand{\axlbl}[1]{}\renewcommand{\axlbl}[1]{{\footnotesize\color{slate} #1}}%
\providecommand{\fsm}[1]{}\renewcommand{\fsm}[1]{{\footnotesize #1}}%
\providecommand{\fsmbf}[1]{}\renewcommand{\fsmbf}[1]{{\footnotesize\bfseries #1}}%
\vbox to 216.00bp{\hbox to 456.00bp{\color{ink}%
  \begin{picture}(456.00,216.00)(0,0)%
    \put(0,0){\includegraphics[width=456.00bp,height=216.00bp]{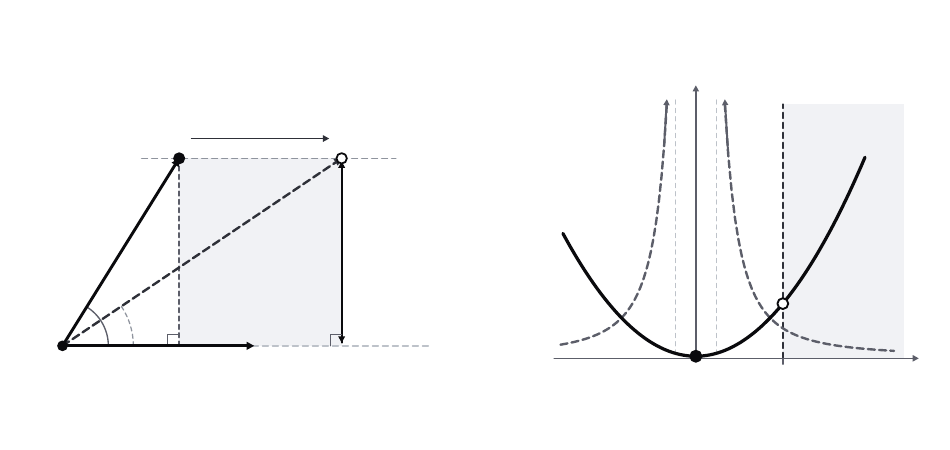}}%
    \put(13.00,192.00){\parbox{210.00bp}{\centering \ptitle{a}{Borel shear vs.\ Schur height}}}
    \put(63.00,34.00){\parbox{26.00bp}{\centering \fsmbf{$c$}}}
    \put(52.00,108.00){\parbox{26.00bp}{\raggedleft \fsmbf{$s$}}}
    \put(103.00,155.00){\parbox{44.00bp}{\centering \fsm{$+\,uc$}}}
    \put(118.00,91.00){\parbox{44.00bp}{\raggedright \fsm{$s+uc$}}}
    \put(170.00,88.00){\parbox{56.00bp}{\raggedright \fsmbf{$\sqrt{S_{F|C}}$}}}
    \put(52.00,68.00){\parbox{24.00bp}{\raggedright \fsm{$\theta$}}}
    \put(28.00,9.00){\parbox{180.00bp}{\centering \axlbl{Strict height invariance}}}
    \put(244.00,192.00){\parbox{214.00bp}{\centering \ptitle{b}{Safe-denominator $t^2$ traversal}}}
    \put(265.76,150.00){\parbox{48.00bp}{\raggedleft \fsm{blow-up}}}
    \put(380.76,150.00){\parbox{68.00bp}{\raggedright \fsm{$G_F^{-1}\!\sim t^{-2}$}}}
    \put(261.00,114.00){\parbox{52.00bp}{\centering \fsmbf{$S_{VV}\!\sim c_2^2 t^2$}}}
    \put(382.88,67.00){\parbox{56.00bp}{\centering \fsm{locked cone}}}
    \put(323.00,28.00){\parbox{22.00bp}{\centering \fsm{$0$}}}
    \put(358.76,28.00){\parbox{34.00bp}{\centering \fsm{$t_{\mathrm{birth}}$}}}
    \put(267.00,9.00){\parbox{168.00bp}{\centering \axlbl{Mode amplitude $t$}}}%
  \end{picture}\hss}\vss}%
\endgroup

%% file: chapters/ch11_grassmannian_matrix_amgm/s03_matrix_amgm_two_zone_cones.tex
\subsection{Matrix AM--GM Floors}
\label{sec:matrix-amgm-cones}

In forward-and-backward propagation, primal features $C_\ell$ move up the stack while dual sensitivities $V_\ell$ pull back down the transpose chain, meeting naturally in the cross-pairing $F_\ell = V_\ell^\top C_\ell$. That two-sided pairing resolves the trace-inflation obstruction under unipotent Borel shears that defeats single-matrix Gram bounds (Remark~\ref{rem:ch10-dinh-gauge}). Once Lemma~\ref{lem:ch10-block-schur-transfer} shows that a coarse-to-fine Borel shear $H_F \mapsto H_F + H_C M_{CF}$ preserves $\det G = \det G_{CC}\det S_F(G)$, it is tempting to certify Euclidean gradient descent---which steps along $\Phi^\top \hat{R}$ rather than the natural gradient $G^{-1}\Phi^\top \hat{R}$---using the single-matrix rational floor $G \succeq \bigl(\det G / (\tr G)^{r-1}\bigr) I_r$ (Lemma~\ref{lem:app-rational-schur-calculus}\textup{(2)}). Under a unipotent Borel shear, however, $\det G$ stays fixed while $\tr G$ inflates quadratically in $\|M_{CF}\|_F$ (gaining $\|H_C M_{CF}\|_F^2$ in the fine block), crushing $\det G / (\tr G)^{r-1} \to 0$ even while the orthogonal fine height $S_F(G)$ stands wide open. Because unipotent triangular shears have determinant~$1$ on both primal and dual frames, the pairing determinant $\mathcal{A}_\ell = \det(V_\ell^\top C_\ell)$ cancels shears on both sides simultaneously, and polynomial Matrix AM--GM $(\tr(AB))^r \ge r^r\det A\det B$ lower-bounds the coupled descent trace $\tr(M^\top D_{\ell+1} M G_\ell)$ directly from $\mathcal{A}_\ell^2$ without ever placing $\tr G_\ell$ in a denominator.

Alongside multi-axis determinant growth, a finite-width fiber must keep energy spread across its active bulk rather than letting a few outlier neurons monopolize the norm. The fourth-moment participation ratio $\mathrm{IPR}_4(z)$ measures this concentration directly ($\mathrm{IPR}_4 = 1$ on a flat vector versus $\mathrm{IPR}_4 = m$ on a single-coordinate spike), while a two-zone active-versus-tail partition $[m] = I_{\mathrm{act}} \sqcup I_{\mathrm{tail}}$ mirrors a Jet Mother Wavelet's active core and decaying tail: whenever active inner units receive larger gains than outer tail units without overtaking their magnitudes, spike concentration pinches downward automatically.

Call gains $c_1, \dots, c_m \ge 1$ \emph{radially non-increasing and no-overtaking} on $z \in \mathbb{R}^m \setminus \{0\}$ if $|z_i| \le |z_j| \implies c_j \le c_i$ and $|c_i z_i| \le |c_j z_j|$. Partition $[m] = I_{\mathrm{act}} \sqcup I_{\mathrm{tail}}$ ($|I_{\mathrm{act}}| \ge 1$) with $w_i \ge w_{\mathrm{act}} > 0$ on $I_{\mathrm{act}}$ and $0 \le w_i \le w_{\mathrm{tail}} \le w_{\mathrm{act}}$ on $I_{\mathrm{tail}}$, set $C(z) := \sum_{i \in I_{\mathrm{act}}} z_i^2$ and $P(z) := \sum_{i \in I_{\mathrm{tail}}} z_i^2$, and call $(z, w)$ \emph{radially two-zone separated} ($0 \le R_{\mathrm{act}} < R_{\mathrm{tail}}$) if $|z_j| \le R_{\mathrm{act}}$ ($w_j = w_{\mathrm{act}}$) or $|z_j| \ge R_{\mathrm{tail}}$ ($w_j = w_{\mathrm{tail}}$) for every $j \in [m]$.

\begin{theorem}[Matrix AM--GM and Kurtosis Pinching]\label{prop:ch10-matrix-amgm-and-pinching}
Under Definition~\ref{def:ch14-grassmannian-bundle} and the setup above ($r, L, m \ge 1$, $d_{\min} \ge 0$):
\leavevmode
\begin{enumerate}[label=\textup{(\arabic*)},leftmargin=2.2em,itemsep=1pt]
  \item \emph{PSD Matrix AM--GM floor:} Every $A, B \in \mathrm{Sym}^r(\mathbb{R})$ with $A, B \succeq 0$ obeys $\tr(AB) \ge r(\det A\,\det B)^{1/r}$; hence for every $M \in \mathbb{R}^{r \times r}$,
  \begin{equation}\label{eq:matrix-amgm-floor}
    \tr(M^\top M G_L) + \sum_{\ell=0}^{L-1} d_{\min}^2 \tr(M^\top D_{\ell+1} M G_\ell) \;\ge\; (L + 1)\, r\, |\det M|^{\frac{2}{r}}\, d_{\min}^{\frac{2L}{L+1}}\Bigl(\det G_0 \prod_{\ell=1}^L \mathcal{A}_\ell^2\Bigr)^{\frac{1}{r(L+1)}}.
  \end{equation}
  \item \emph{Radially damped kurtosis pinching:} For radially non-increasing, no-overtaking $c_j \ge 1$, $z_j^+ := c_j z_j$ contracts $\mathrm{IPR}_4(z^+) \le \mathrm{IPR}_4(z)$ and $\sum_j |z_j^+|^{2p}/(\sum_j (z_j^+)^2)^p \le \sum_j |z_j|^{2p}/(\sum_j z_j^2)^p$ ($p \ge 1$).
  \item \emph{Two-zone $P/C$ cone contraction:} For $\alpha \ge 0$ and $C(z) > 0$, $z_i^+ := (1 + \alpha w_i)z_i$ enforces $P(z^+)/C(z^+) \le \bigl(\frac{1 + \alpha w_{\mathrm{tail}}}{1 + \alpha w_{\mathrm{act}}}\bigr)^2 P(z)/C(z)$.
  \item \emph{Joint two-zone pinching:} If $(z, w)$ is radially two-zone separated with $(1 + \alpha w_{\mathrm{act}})R_{\mathrm{act}} \le (1 + \alpha w_{\mathrm{tail}})R_{\mathrm{tail}}$ ($\alpha \ge 0$), then $z_j^+ := (1 + \alpha w_j)z_j$ contracts $\mathrm{IPR}_4(z^+) \le \mathrm{IPR}_4(z)$ and every normalized $2p$-moment ($p \ge 1$).
\end{enumerate}
\end{theorem}

Inequality~\eqref{eq:matrix-amgm-floor} converts the doubly shear-invariant cross-pairing determinants $\mathcal{A}_\ell = \det(V_\ell^\top C_\ell)$ directly into a trace-free, eigenvalue-free lower bound on total Euclidean gradient energy across arbitrary depth $L$---eliminating all intermediate traces $\operatorname{tr} G_\ell, \operatorname{tr} D_\ell$ and triangular shears, and powering unfrozen multi-layer descent in Part~IV. Even the Matrix AM--GM step itself needs no eigenvalues, matrix square roots, or unit-sphere compactness: clearing the $r$-th root via rational $LDL^\top$ Schur pivots closes every inequality below over an arbitrary ordered field $\mathbb{F}$.

\begin{lemma}[Rational Ordered-Field Schur Calculus]\label{lem:app-rational-schur-calculus}
Over any ordered field $\mathbb{F}$ and $r \ge 1$, using only $(+, -, \times, \div)$ via $A = L_0 D L_0^\top$ ($D = \mathrm{diag}(S_1(A), \dots, S_r(A))$ when $A \succ 0$, zero eigenvalues or square roots; Appendix~\ref{app:supporting-lemmas}):
\leavevmode
\begin{enumerate}[label=\textup{(\arabic*)},leftmargin=2.2em,itemsep=1pt]
  \item \emph{Polynomial Matrix AM--GM:} For all $A, B \in \Sym^r(\mathbb{F})$ with $A, B \succeq 0$, $(\tr(AB))^r \ge r^r\det A\,\det B$.
  \item \emph{Rational Loewner floors:} $0 \prec G \preceq I_r \implies G \succeq (\det G)I_r$, and $M \succ 0 \implies M \succeq \bigl(\det M/(\tr M)^{r-1}\bigr)I_r$.
  \item \emph{Primal--dual projection sandwich:} Whenever $V, H \in \mathbb{F}^{m \times r}$ satisfy $H^\top H \succ 0$ and $V^\top V \succeq 0$, one has $V^\top H(H^\top H)^{-1}H^\top V \succeq \allowbreak \rho_{\mathrm{align}}(V, H)(V^\top V)$.
  \item \emph{Skew sandwich and Sylvester map:} For $S \succ 0$ and $K \in \Skew(r)$, one has $(S + K)^\top S^{-1}(S + K) = S + K^\top S^{-1} K \succeq S$, $(\det(S + K))^2 \ge (\det S)^2$, and $\mathcal{L}_S(K) := S K + K S$ is bijective on $\Skew(r)$.
\end{enumerate}
\end{lemma}

\begin{table}[ht]
\centering\small\setlength{\tabcolsep}{5pt}\renewcommand{\arraystretch}{1.28}
\caption{Three nested levels of mean elevation under Ratchet Flow across Parts~II--III.}\label{tab:mean-variance-ratchet-levels}
\begin{tabular}{@{}>{\raggedright\arraybackslash}p{0.19\textwidth}>{\raggedright\arraybackslash}p{0.27\textwidth}>{\raggedright\arraybackslash}p{0.23\textwidth}>{\raggedright\arraybackslash}p{0.24\textwidth}@{}}
\toprule
Level & Mean--Variance Split & Alignment Measure & Dilution / Ratchet Law \\
\midrule
\textbf{1.\ $k$-Copy} & $\sum_{j=1}^k\|v_j\|^2 = \frac{1}{k}\|v\|^2 + D$ & $\Delta\tau = D/\|v\|^2$ & $D^+ = D$; $\Delta\tau$ dilution \\
\textbf{2.\ Interface} ($r{=}1$) & $\|p\|^2 = F^2/\|h\|^2 + D_V$ & $p_V = \cos^2\theta_V$ & $\tan^2\theta_V$ dilution; Dinh pair \\
\textbf{3.\ Bundle} ($r{\ge}1$) & $(G_\ell, D_\ell, F_\ell)$; $H = H_{\mathrm{coh}} + H_\perp$ & $\rho_{\mathrm{align}} = \frac{(\det F_\ell)^2}{\det G_\ell\det D_\ell}$ & Schur $S_{\mathrm{fine}}$, \eqref{eq:matrix-amgm-floor}, $P/C$ cone \\
\bottomrule
\end{tabular}
\end{table}

Table~\ref{tab:mean-variance-ratchet-levels} unifies the three nested tiers of mean elevation developed so far, from tied $k$-copy fibers in Chapter~\ref{sec:ch2} to rank-$r$ Grassmannian bundles here. Chapter~\ref{sec:hyperbolic-coupled-chapter} next allows primal features $C_\ell$ and dual frames $V_\ell$ to update simultaneously at finite step size $\eta > 0$, showing how coupled motion heals misalignment and locks both channels inside bilateral cones.

%% file: chapters/ch12_hyperbolic_coupled_alignment/index.tex
\section{Cone Locking}
\label{sec:hyperbolic-coupled-chapter}
\label{sec:bilateral-bregman-chapter}

Chapter~\ref{sec:ratchet-flow-semigroup} established instantaneous one-way pullback and shear-invariant propagation along the primal--dual pair $(C_\ell, V_\ell)$. This chapter now couples forward features $C$ and backward sensitivities $V$ reciprocally at a finite step size $\eta > 0$. Because each side acts as the gradient multiplier for the other, their sum $C + V$ and difference $C - V$ separate naturally into an amplifying aligned channel and a contracting mismatch channel. Far from destabilizing training or requiring one layer to be frozen while the other moves, simultaneous finite-step updates pull primal and dual norms into balance and lock their subspaces together---a stabilizing tooth that disappears only when one sends $\eta \to 0$ and reduces the discrete step to a reversible determinant-$1$ flow.

This chapter develops coupled locking and finite-horizon stopping in four steps. Section~\ref{sec:where-ratchet-teeth-come-from} identifies the $(1 - s^2)$ causal-cone contraction separating discrete coupled updates from reversible Lorentz transformations $SO^+(1, 1)$, and proves how $\eta \to 0$ erases it. Section~\ref{sec:coupled-holonomy-escape} lifts sum--difference coordinates $(U, W) = (C \pm V)$ to rank-$r$ matrix frames, establishing one-step healing from exact orthogonality and $O(\eta^2)$ two-batch holonomy escape from anti-aligned saddles. Sections~\ref{sec:why-unchecked-elevation-fails}--\ref{sec:ratchet-bregman-quenching} keep both channels bounded away from degeneracy inside bilateral PSD Loewner cones, and Section~\ref{sec:ratchet-foliations} establishes exponential Bregman--margin self-quenching---showing how cross-entropy quiets resolved coarse stages on its own while leaving dormant kernel fibers $\ker J(\theta_t)$ at rest.

\input{chapters/ch12_hyperbolic_coupled_alignment/s01_where_ratchet_teeth_come_from}
\input{chapters/ch12_hyperbolic_coupled_alignment/s03_coupled_sum_difference_holonomy_escape}
\input{chapters/ch13_bilateral_cones_bregman_quenching/index}

%% file: chapters/ch12_hyperbolic_coupled_alignment/s01_where_ratchet_teeth_come_from.tex
\subsection{Where Ratchet Teeth Come From}
\label{sec:where-ratchet-teeth-come-from}

Chapter~\ref{sec:ratchet-flow-semigroup} analyzed one-way propagation under determinant-$1$ Borel shears $\bigl(\begin{smallmatrix} 1 & 0 \\ g & 1 \end{smallmatrix}\bigr)$, which preserve oriented parallelogram area across coarse-to-fine blocks without contracting primal--dual imbalance. Once forward and backward channels couple reciprocally at finite step $s \in (0, 1)$, $(c', v') = (c + s v,\, v + s c)$, sum--difference coordinates $u := c + v$ and $w := c - v$ ($u w = c^2 - v^2$) evolve as $u' = (1 + s)u$ and $w' = (1 - s)w$, giving
\[
  (c')^2 - (v')^2 \;=\; u' w' \;=\; (1 - s^2)\,(c^2 - v^2).
\]
Starting from $(c_0, v_0) = (1, 0)$ at $s = \tfrac{1}{2}$, one step reaches $(c_1, v_1) = (1, \tfrac{1}{2})$: $u_1 = \tfrac{3}{2}$ grows, $w_1 = \tfrac{1}{2}$ shrinks, imbalance contracts to $c_1^2 - v_1^2 = \tfrac{3}{4}$, and positive pairing $c_1 v_1 = \tfrac{1}{2} > 0$ ignites immediately.

Passing from the continuous-time Lorentz boost $\exp(t\sigma_x) = \bigl(\begin{smallmatrix} \cosh t & \sinh t \\ \sinh t & \cosh t \end{smallmatrix}\bigr) \in SO^+(1, 1)$ ($\sigma_x = \bigl(\begin{smallmatrix} 0 & 1 \\ 1 & 0 \end{smallmatrix}\bigr)$, $\det = 1$, a reversible group conserving $c^2 - v^2$) to the finite discrete step $I + s\sigma_x = \bigl(\begin{smallmatrix} 1 & s \\ s & 1 \end{smallmatrix}\bigr)$ ($\det = 1 - s^2 \in (0, 1)$) is a phase transition from a reversible Lorentz group to an irreversible \emph{Causal Cone Compression Semigroup}. The discrete step acts as a one-way pawl (a ``ratchet tooth''), amplifying $(1 + s)^t u_0$ while damping $(1 - s)^t w_0$. Because $1 - s^2 = 1 - \Theta(\eta^2)$ departs from~$1$ only at second order when $s = \Theta(\eta)$, taking the continuum limit $\eta \to 0$ drives the per-unit-time contraction rate $-s^2/\eta = -\Theta(\eta)$ to~$0$, restoring the reversible $\det = 1$ group and shaving the teeth off the ratchet.

%% file: chapters/ch12_hyperbolic_coupled_alignment/s03_coupled_sum_difference_holonomy_escape.tex
\subsection{Self-Alignment and Saddle Escape}
\label{sec:coupled-holonomy-escape}

Writing rank-$r$ coupled updates in matrix sum--difference coordinates $(U, W) = (C + V, C - V)$ decouples their bilinear cross-term even when initialization starts outside an aligned cone. At exact primal--dual orthogonality $V_0^\top C_0 = 0$, the initial pairing vanishes, yet any non-degenerate sum $U_0^\top U_0 \succ 0$ heals the pairing determinant in a single finite step. Even on an anti-aligned saddle $V_0 = -C_0$ ($U_0 = 0$), where symmetric full-batch updates remain stuck forever, alternating two mini-batches with a skew-symmetric contrast $K^\top = -K \neq 0$ generates a nonzero $O(\eta^2)$ commutator $S K + K S$ that kicks $U_2$ directly out of the saddle.

\begin{definition}[Coupled Sum--Difference Coordinates and Bilinear Step]
\label{def:coupled-sum-diff-step}
For $C, V \in \mathbb{R}^{m \times r}$ ($m, r \ge 1$), coupling $M \in \mathbb{R}^{r \times r}$, and $\eta > 0$, set $U := C + V$, $W := C - V$, and $(C', V') := (C + \eta V M^\top,\, V + \eta C M)$, writing $U_t := C_t + V_t$, $W_t := C_t - V_t$, $G_{C_t} := C_t^\top C_t$, and $G_{V_t} := V_t^\top V_t$ along $(C_t, V_t)_{t \ge 0}$.
\end{definition}

At $M = I_r$, $P_1 := V_1^\top C_1 = V_0^\top C_0 + \eta(G_{C_0} + G_{V_0}) + \eta^2(V_0^\top C_0)^\top$; choosing $Q \in \mathrm{GL}_r(\mathbb{R})$ whose last $q \ge 1$ columns span $\ker(V_0^\top C_0)$ ($p + q = r$) partitions $Q^\top P_1 Q = \bigl(\begin{smallmatrix} P_{1,RR} & P_{1,RK} \\ P_{1,KR} & P_{1,KK} \end{smallmatrix}\bigr)$ on $C_0 Q = [C_R, C_K]$, $V_0 Q = [V_R, V_K]$. On the anti-aligned saddle $U_0 = 0$ ($V_0 = -C_0$, $C_0^\top C_0 \succ 0$), for skew $K_1, K_2 \in \Skew(r)$ with $\ker(S K_1 + K_1 S) \cap \ker(S K_2 + K_2 S) = \{0\}$, set $G_{\mathrm{pairs}} := \sum_{i=1}^2 (U_2^{(i)})^\top U_2^{(i)}$ across $(S \pm K_i)$ and $G_{\mathrm{cycle}} := H_{12}^\top H_{12} + H_{23}^\top H_{23} + H_{31}^\top H_{31}$ for two-step ordering commutators $H_{ab} := U_{ab} - U_{ba}$ on $(S + K_1, S + K_2, S - K_1 - K_2)$.

\begin{theorem}[Coupled Self-Alignment and One-Step Schur Healing]
\label{thm:ch10-coupled-bonding-holonomy}
Under Definition~\ref{def:coupled-sum-diff-step} for $C, V \in \mathbb{R}^{m \times r}$:
\leavevmode
\begin{enumerate}[label=\textup{(\arabic*)},leftmargin=2.2em,itemsep=1pt]
  \item \emph{Width capacity:} If $m < r$, then $\det G_C = \det G_V = \det(V^\top C) = \rho_{\mathrm{align}}(V, C) = 0$ identically.
  \item \emph{One-step Schur healing:} If $m \ge r$, $M = I_r$, $\eta > 0$, $\det(V_0^\top C_0) = 0$, and $U_0^\top U_0 \succ 0$, then $P_{1,KK} = \eta(G_{C_K} + G_{V_K}) \succ 0$ and $\det(P_1) \neq 0 \iff \det(P_{1,RR} - P_{1,RK} P_{1,KK}^{-1} P_{1,KR}) \neq 0$ (giving $P_1 = \eta U_0^\top U_0 \succ 0$ at $V_0^\top C_0 = 0$).
  \item \emph{Finite-horizon cone lock:} For $m \ge r$, $M = I_r$, $\eta \in (0, 1)$, and $U_0^\top U_0 \succeq \mu_U I_r \succ 0$, $(U_t, W_t) = ((1 + \eta)^t U_0, (1 - \eta)^t W_0)$ satisfies $G_{C_t}, G_{V_t} \succ 0$ and $\rho_{\mathrm{align}}(V_t, C_t) \ge \rho_0 > 0$ for all $t \ge T$ (for finite $T \ge 1, \rho_0 > 0$).
\end{enumerate}
\end{theorem}

\begin{theorem}[Quadratic Holonomy Escape from Anti-Aligned Saddles]
\label{thm:ch12-holonomy-saddle-escape}
Under Definition~\ref{def:coupled-sum-diff-step} at $U_0 = 0$ ($V_0 = -C_0$, $C_0^\top C_0 \succ 0$, $\eta > 0$):
\leavevmode
\begin{enumerate}[label=\textup{(\arabic*)},leftmargin=2.2em,itemsep=1pt]
  \item \emph{Symmetric saddle trap:} Every symmetric step $M = S = S^\top$ traps $U_t = 0$ for all $t \ge 0$.
  \item \emph{Quadratic $\eta^2$ ignition ($r \ge 2$):} For $S \succ 0$ and $K^\top = -K \neq 0$, alternating $M_1 = S + K$, $M_2 = S - K$ satisfies $S K + K S \neq 0$ and ignites $U_2 = 2\eta^2 C_0(S K + K S) \neq 0$.
  \item \emph{Even- vs.\ odd-rank cone entry:} One pair $(S \pm K)$ yields $U_2^\top U_2 \succ 0$ iff $r$ is even and $\det(S K + K S) \neq 0$; for odd $r \ge 3$, $\det(S K + K S) = 0$, while multi-batch holonomy achieves $G_{\mathrm{pairs}}, G_{\mathrm{cycle}} \succ 0$ (via Lemma~\ref{lem:app-rational-schur-calculus}\textup{(4)}; Appendix~\ref{app:proofs}).
\end{enumerate}
\end{theorem}

The even-versus-odd split in Theorem~\ref{thm:ch12-holonomy-saddle-escape}\textup{(3)} has a transparent linear-algebraic origin: for symmetric $S$ and skew-symmetric $K$, the anticommutator $S K + K S$ is itself skew-symmetric, and every odd-order skew-symmetric matrix carries at least one zero-eigenvalue direction ($\det(S K + K S) = 0$). Combining two independent batch pairs $(S \pm K_1, S \pm K_2)$ whose Sylvester images intersect only at $0$---or cycling across three non-commuting batches---eliminates that lone kernel direction and opens the full $r$-plane. Once coupled steps enter an aligned cone, Sections~\ref{sec:why-unchecked-elevation-fails}--\ref{sec:ratchet-foliations} keep both sides positive definite and halt updates cleanly as margins saturate.

%% file: chapters/ch13_bilateral_cones_bregman_quenching/index.tex
\input{chapters/ch13_bilateral_cones_bregman_quenching/s01_why_unchecked_elevation_fails}
\input{chapters/ch13_bilateral_cones_bregman_quenching/s02_bilateral_cones_crossover_margin}
\input{chapters/ch13_bilateral_cones_bregman_quenching/s03_bregman_self_quenching_dormant_fibers}

%% file: chapters/ch13_bilateral_cones_bregman_quenching/s01_why_unchecked_elevation_fails.tex
\subsection{Bilateral Cones and Margin Quenching}
\label{sec:why-unchecked-elevation-fails}

Sustaining multi-stage feature learning across long horizons requires both channels of a primal--dual pair $(C_\ell, V_\ell)$ (Definition~\ref{def:ch14-grassmannian-bundle}) to stay open together and resolved coarse stages to quiet down on their own. Unilateral growth of $G_\ell = C_\ell^\top C_\ell$ cannot by itself lower-bound the cross-pairing $\mathcal{A}_\ell = \det(V_\ell^\top C_\ell)$ if its dual partner $D_\ell = V_\ell^\top V_\ell$ drains toward $0$ under a reciprocal rescaling $(\lambda C_\ell, \lambda^{-1} V_\ell)$ or twists toward $\det(V_\ell^\top C_\ell) = 0$. Locking \emph{bilateral} Loewner cones ($G_\ell \succeq \underline{\gamma}_G I_r \succ 0$ and $D_\ell \succeq \underline{\gamma}_D I_r \succ 0$) under Grassmannian alignment $\rho_{\mathrm{align}}(V_\ell, C_\ell) \ge \rho_0 > 0$ keeps both factors of the Matrix AM--GM floor~\eqref{eq:matrix-amgm-floor} strictly positive at every cut.

At the output interface, the outer loss~\textup{(\textbf{T2})} determines whether a resolved coarse feature steps aside for finer stages or keeps disturbing the stack. Under the quadratic potential $\frac{1}{2}(m - 1)^2$, pushing margin $m$ past~$1$ creates an \emph{unbounded linear reverse pull} $m - 1 > 0$ ($+4$ at $m = 5$) that opposes further growth and sends large gradients back through hidden layers. Under softmax cross-entropy or $\ell_\beta(m) = \log(1 + e^{-\beta m})$, softmax probabilities saturate smoothly toward~$1$ as margin opens: residuals decay exponentially ($e^{-5} < 0.007$ at $m = 5$, and $\le (C - 1)e^{-\gamma}$ on the $C$-simplex), halting parameter drift at a finite horizon while adjoint orthogonality leaves dormant kernel fibers $\ker J(\theta_t)$ untouched.

%% file: chapters/ch13_bilateral_cones_bregman_quenching/s02_bilateral_cones_crossover_margin.tex
\subsection{Bilateral Cone Retention}
\label{sec:ratchet-bregman-quenching}

Work under Definition~\ref{def:ch14-grassmannian-bundle} with $C \ge 2$, $r = C - 1$, Loewner floors $\underline{\gamma}_G, \underline{\gamma}_D > 0$, alignment floor $\rho_0 > 0$, and rates $\kappa_{G,\ell}, \kappa_{D,\ell} \ge 0$ ($\ell \in [L]$).

\begin{theorem}[Bilateral Cone Propagation]
\label{prop:ch10-bilateral-cones-horizon}
If at $t_0$ every cut $\ell \in [L]$ satisfies $G_\ell(t_0) \succeq \underline{\gamma}_G I_r \succ 0$, $D_\ell(t_0) \succeq \underline{\gamma}_D I_r \succ 0$, and $\rho_{\mathrm{align}}(V_{t_0,\ell}, C_{t_0,\ell}) \ge \rho_0$, and every step $t \ge t_0$ obeys $G_\ell(t+1) \succeq_{\mathrm{rel}} (1 + \kappa_{G,\ell})G_\ell(t)$, $D_\ell(t+1) \succeq_{\mathrm{rel}} (1 + \kappa_{D,\ell})D_\ell(t)$, and $\rho_{\mathrm{align}}(V_{t+1,\ell}, C_{t+1,\ell}) \ge \rho_0$, then for all $t \ge t_0$ and $\ell \in [L]$ we have $G_\ell(t) \succeq \underline{\gamma}_G I_r$, $D_\ell(t) \succeq \underline{\gamma}_D I_r$, $\mathcal{A}_\ell(t)^2 \ge \rho_0\det G_\ell(t)\det D_\ell(t)$, and
\[
  \det G_\ell(t) \;\ge\; (1 + \kappa_{G,\ell})^{r(t-t_0)} \det G_\ell(t_0) > 0,
  \qquad
  \det D_\ell(t) \;\ge\; (1 + \kappa_{D,\ell})^{r(t-t_0)} \det D_\ell(t_0) > 0,
\]
feeding directly into~\eqref{eq:matrix-amgm-floor} (and extending under Borel shears via sequential Schur dominance $S_k$ in Theorem~\ref{prop:ch10-ratchet-metric-algebra}\textup{(2)}).
\end{theorem}

Theorem~\ref{prop:ch10-bilateral-cones-horizon} turns bilateral cone membership into an inductive invariant: as long as each step preserves positive definiteness and alignment floor $\rho_0$, the paired determinant $\mathcal{A}_\ell(t)^2 \ge \rho_0\det G_\ell(t)\det D_\ell(t)$ cannot collapse even under arbitrary internal rescalings. On the $C$-simplex ($p_c = e^{f_c}/\sum_{j=1}^C e^{f_j}$, $r_{\mathrm{cl}} := \|p - e_y\|_2$), opening target gap $f_y - f_c \ge M \ge 0$ ($\forall c \neq y$) simultaneously quenches non-target probability mass to $1 - p_y \le (C - 1)e^{-M}$ and residual norm to $r_{\mathrm{cl}} \le \sqrt{2}(1 - p_y) \le \sqrt{2}(C - 1)e^{-M}$. Under coherent drift $\theta_{\mathrm{coh}} \le \bar{K}_{\mathrm{cl}}\eta(w_{\mathrm{cl}}/C)r_{\mathrm{cl}}$ and transverse noise floor $\theta_{\mathrm{trans}} \ge \underline{K}_{\mathrm{priv}}\eta\rho_{\mathrm{noise}} r_{\mathrm{priv},\min}$ ($\bar{K}_{\mathrm{cl}}, w_{\mathrm{cl}}, \underline{K}_{\mathrm{priv}}, \rho_{\mathrm{noise}}, r_{\mathrm{priv},\min}, \eta > 0$), once $M$ crosses the crossover margin
\[
  M_{\mathrm{cross}}(\rho_{\mathrm{noise}}, C) \;:=\; \log\!\left(\frac{\sqrt{2}\,(C - 1)\,\bar{K}_{\mathrm{cl}}\,w_{\mathrm{cl}}}{C\,\underline{K}_{\mathrm{priv}}\,\rho_{\mathrm{noise}}\,r_{\mathrm{priv},\min}}\right),
\]
matching~\eqref{eq:jet-relativity-horizon-only}, the coherent gradient drops below ambient transverse noise ($\theta_{\mathrm{coh}} < \theta_{\mathrm{trans}}$) and self-regulates without external early-stopping heuristics. Crucially, the factor $(C - 1)/C < 1$ keeps $M_{\mathrm{cross}}(\rho_{\mathrm{noise}}, C)$ \emph{uniformly bounded across arbitrary class counts $C$}, rather than diverging as $\log C$ (Proposition~\ref{prop:ch13-simplex-crossover}, Appendix~\ref{app:proofs}).

%% file: chapters/ch13_bilateral_cones_bregman_quenching/s03_bregman_self_quenching_dormant_fibers.tex
\subsection{Bregman Self-Quenching}
\label{sec:ratchet-foliations}

Controlling finite-step descent across nonsmooth $\JMk{3}$ kinks works cleanly when smoothness is placed on the outer loss $\mathcal{L}$ in logit space rather than on the kinked network $\Phi$ in parameter space. Because $\mathcal{L}$ obeys a global quadratic Bregman upper bracket in output coordinates, any kink-crossing step residual (the Carry $r_t$) enters $\mathcal{L}(\Phi(\theta_{t+1}))$ as an exact finite Carry remainder absorbed directly into the first-order descent budget without differentiating $\Phi$ twice, while directions in $\ker J(\theta_t)$ receive zero backpropagated gradient ($g_t = J(\theta_t)^*\nabla\mathcal{L}(\Phi(\theta_t)) \perp \ker J(\theta_t)$) and remain frozen in place (verified on logistic/LSE and refuted on quadratic MSE in Proposition~\ref{prop:ch13-exponential-vs-quadratic}, Appendix~\ref{app:proofs}).

\begin{definition}[Bregman--Margin Self-Regulating Loss Class]
\label{def:bregman-margin-loss-class}
For finite $I$, $\mathrm{margin} : \mathbb{R}^I \to \mathbb{R}$, $\mathcal{L} : \mathbb{R}^I \to \mathbb{R}_{\ge 0}$, $\nabla\mathcal{L} : \mathbb{R}^I \to \mathbb{R}^I$, $L_{\mathrm{smooth}} > 0$, non-increasing $\psi_{\mathrm{quench}} : \mathbb{R} \to \mathbb{R}_{\ge 0}$, and $(\varepsilon_{\mathrm{cap}}, M_{\mathrm{cap}}) \in \mathbb{R}_{>0} \times \mathbb{R}$, write $\mathcal{L} \in \mathcal{B}_{\mathrm{quench}}(I, \mathrm{margin})$ if:
\begin{enumerate}[label=\textup{(\roman*)},leftmargin=2.2em,itemsep=1pt]
  \item \emph{Global Bregman smoothness:} $D_{\mathcal{L}}(z + u \| z) := \mathcal{L}(z + u) - \mathcal{L}(z) - \langle\nabla\mathcal{L}(z), u\rangle \in \bigl[0, \frac{L_{\mathrm{smooth}}}{2}\|u\|_2^2\bigr]$ ($\forall z, u \in \mathbb{R}^I$).
  \item \emph{Target-cutoff margin attainability:} $\exists z_{\mathrm{cap}} \in \mathbb{R}^I,\; M_{\mathrm{cap}} \le \mathrm{margin}(z_{\mathrm{cap}})$.
  \item \emph{Finite-window margin quenching:} $\forall z \in \mathbb{R}^I,\; \|\nabla\mathcal{L}(z)\|_2^2 \le \psi_{\mathrm{quench}}(\mathrm{margin}(z))$ with $\psi_{\mathrm{quench}}(M_{\mathrm{cap}}) \le \varepsilon_{\mathrm{cap}}$.
\end{enumerate}
\end{definition}

Compose $\mathcal{L}$ (satisfying~\textup{(i)}) with $\Phi : \mathbb{R}^P \to \mathbb{R}^I$ and linear operators $J(\theta_t) \in \mathbb{R}^{I \times P}$ under $\theta_{t+1} = \theta_t - \eta g_t$, $g_t := J(\theta_t)^*\nabla\mathcal{L}(\Phi(\theta_t))$, Carry $r_t := \Phi(\theta_{t+1}) - \Phi(\theta_t) + \eta J(\theta_t)g_t$, and $\eta L_{\mathrm{smooth}}\Lambda_1 \le 1$ ($\eta, \Lambda_1, c_{\mathrm{act}}, \varepsilon_{\mathrm{goal}} > 0$). Call $t < T$ \emph{active-step regular} if $\mathcal{L}(\Phi(\theta_t)) > \varepsilon_{\mathrm{goal}}$ implies $\|J(\theta_t)g_t\|_2^2 \le \Lambda_1\|g_t\|_2^2$, $|\langle\nabla\mathcal{L}(\Phi(\theta_t)), r_t\rangle| \le \frac{\eta}{16}\|g_t\|_2^2$, $L_{\mathrm{smooth}}\|r_t\|_2^2 \le \frac{\eta}{24}\|g_t\|_2^2$, and $\|g_t\|_2^2 \ge c_{\mathrm{act}}$.

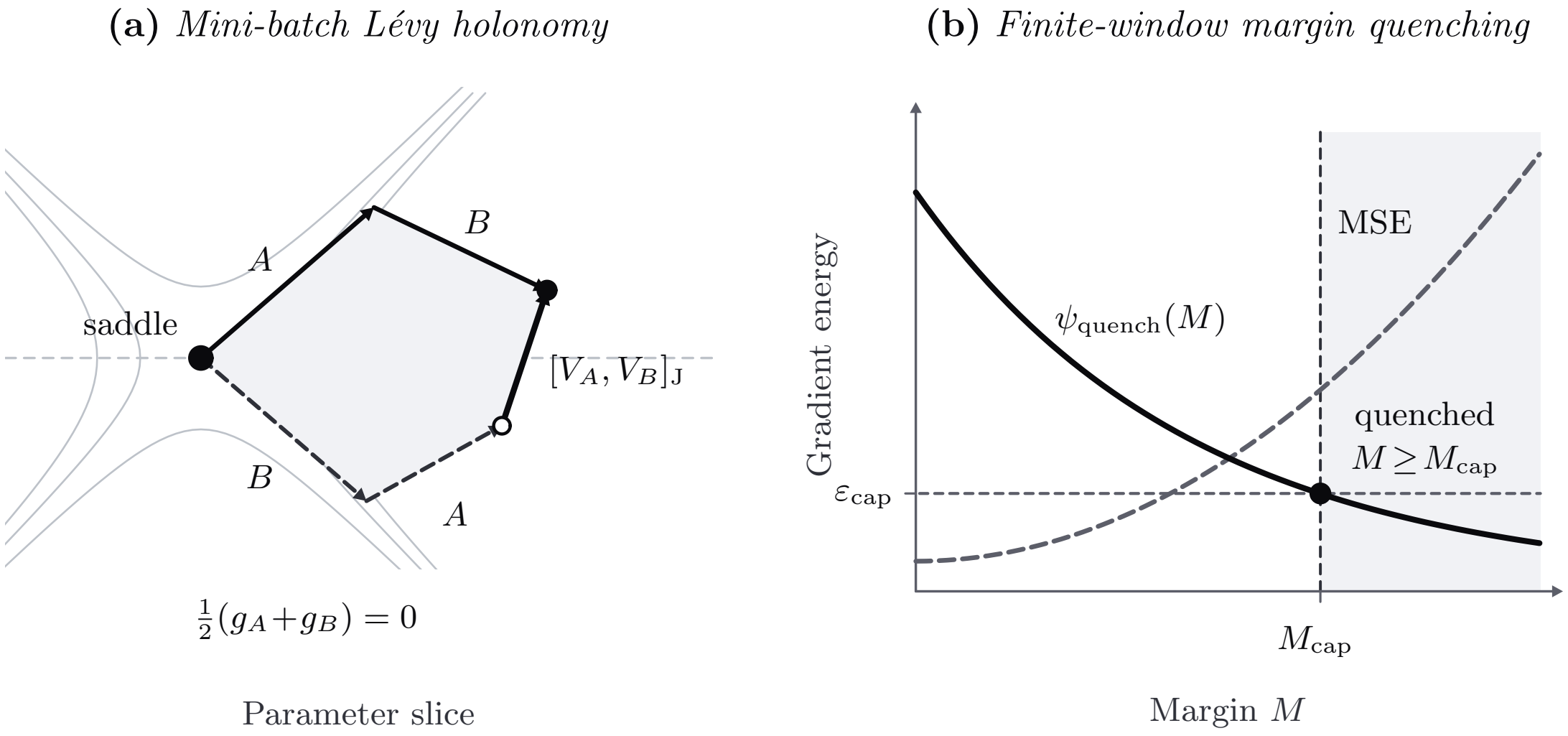
\begin{figure}[ht]
\centering
\resizebox{0.98\textwidth}{!}{\input{figures/fig22_holonomy_and_quenching.tex}}
\caption{Non-commutative escape and finite-window quenching: \textbf{(a)}~a mini-batch L\'evy holonomy loop ($A \to B$ vs.\ $B \to A$) escapes a symmetric saddle where $\frac{1}{2}(g_A + g_B) = 0$; \textbf{(b)}~finite-window margin self-quenching drives gradient energy below $\psi_{\mathrm{quench}}(M) \le \varepsilon_{\mathrm{cap}}$ across $M \ge M_{\mathrm{cap}}$, contrasting with unbounded quadratic MSE gradient growth.}
\label{fig:holonomy-and-quenching}
\end{figure}

\begin{theorem}[Finite-Horizon Bregman Stopping and Dormant-Fiber Locking]
\label{thm:ch10-bregman-margin-loss}
Under the setup above (parts~\textup{(1)}--\textup{(2)} requiring only Definition~\ref{def:bregman-margin-loss-class}\textup{(i)}):
\begin{enumerate}[label=\textup{(\arabic*)},leftmargin=2.2em,itemsep=1pt]
  \item \emph{Finite-horizon arrival:} Under active-step regularity on $t < T$, each active step lowers $\mathcal{L}$ by at least $\Delta_{\mathrm{drop}} := \frac{\eta}{8}c_{\mathrm{act}} > 0$, hitting $\mathcal{L}(\Phi(\theta_t)) \le \varepsilon_{\mathrm{goal}}$ for some $t \le T$ whenever $T \ge \bigl\lceil(\mathcal{L}(\Phi(\theta_0)) - \varepsilon_{\mathrm{goal}})/\Delta_{\mathrm{drop}}\bigr\rceil$.
  \item \emph{Dormant-fiber orthogonality:} $J(\theta_t)v = 0 \implies \langle g_t, v\rangle = 0$ and $\langle v, \theta_{t+1}\rangle = \langle v, \theta_t\rangle$ (Figure~\ref{fig:holonomy-and-quenching}).
  \item \emph{Margin-driven freezing:} Under Definition~\ref{def:bregman-margin-loss-class}\textup{(i)--(iii)}, $\mathrm{margin}(\Phi(\theta_t)) \ge M_*$ yields $\|\nabla\mathcal{L}(\Phi(\theta_t))\|_2^2 \le \psi_{\mathrm{quench}}(M_*)$, and $\|J(\theta_t)g_t\|_2^2 \le B_J^2\|g_t\|_2^2$ gives $\|g_t\|_2^2 \le B_J^2\psi_{\mathrm{quench}}(M_*)$ and $\|\theta_{t+1} - \theta_t\|_2^2 \le \eta^2 B_J^2\psi_{\mathrm{quench}}(M_*)$.
\end{enumerate}
\end{theorem}

\paragraph{Bibliographical notes.}
Finite-matrix congruence, hyperbolic contractions, and bilateral cones parallel Hamilton--DeTurck--Perelman \cite{hamilton1982three,deturck1983deforming,perelman2002entropy}, Lorentz \cite{lorentz1904electromagnetic}, Penrose \cite{penrose1965gravitational}, and Cho--Saul \cite{cho-saul-2009}; log-sum-exp Bregman losses and homogeneous margin asymptotics build on \cite{amari1985differential,arXiv:1807.03748,arXiv:2305.18290,arXiv:1906.05890,arXiv:2006.06657}, whereas Theorem~\ref{thm:ch10-bregman-margin-loss} replaces asymptotic directional convergence with finite-horizon discrete-step stopping and dormant-fiber locking. Part~IV unites Parts~I--III on neural dynamics, culminating in Chapter~\ref{sec:hinge-optimize}'s Cross-Hessian depth hinges, Chapter~\ref{sec:antilazy-ratchet-metric}'s \textbf{Main Theorems~I and~II} on unfrozen Ratchet closure and $2^P \to C$ multimodal folding (Section~\ref{sec:ch15-unfrozen-ratchet}, Theorems~\ref{thm:ch15-unfrozen-euler-ratchet}--\ref{thm:ch15-multimodal-power-folding}), and Chapters~\ref{sec:ratchet-enclosure-chapter}--\ref{sec:necessity-sufficiency}'s Ratchet Enclosure, Dimensional Collapse, and failure witnesses.

%% file: figures/fig22_holonomy_and_quenching.tex
\begingroup
\linespread{1.0}\selectfont\normalfont\normalsize
\setlength{\unitlength}{1pt}%
\setlength{\parindent}{0pt}%
\definecolor{ink}{rgb}{0.04,0.04,0.05}%
\definecolor{slate}{rgb}{0.18,0.19,0.22}%
\definecolor{muted}{rgb}{0.24,0.25,0.28}%
\providecommand{\partsc}[1]{}\renewcommand{\partsc}[1]{{\small\color{slate}P{\scriptsize\kern0.05em A\kern0.05em R\kern0.05em T}~#1}}%
\providecommand{\partch}[1]{}\renewcommand{\partch}[1]{{\scalebox{0.90}{\small\itshape\color{slate} #1}}}%
\providecommand{\partnm}[1]{}\renewcommand{\partnm}[1]{{\small\bfseries\color{ink} #1}}%
\providecommand{\ptitle}[2]{}\renewcommand{\ptitle}[2]{{\small\textbf{(#1)}\ \textit{#2}}}%
\providecommand{\flbl}[1]{}\renewcommand{\flbl}[1]{{\small #1}}%
\providecommand{\fbf}[1]{}\renewcommand{\fbf}[1]{{\small\bfseries #1}}%
\providecommand{\fit}[1]{}\renewcommand{\fit}[1]{{\scalebox{0.90}{\small\itshape\color{slate} #1}}}%
\providecommand{\axlbl}[1]{}\renewcommand{\axlbl}[1]{{\footnotesize\color{slate} #1}}%
\providecommand{\fsm}[1]{}\renewcommand{\fsm}[1]{{\footnotesize #1}}%
\providecommand{\fsmbf}[1]{}\renewcommand{\fsmbf}[1]{{\footnotesize\bfseries #1}}%
\vbox to 216.00bp{\hbox to 456.00bp{\color{ink}%
  \begin{picture}(456.00,216.00)(0,0)%
    \put(0,0){\includegraphics[width=456.00bp,height=216.00bp]{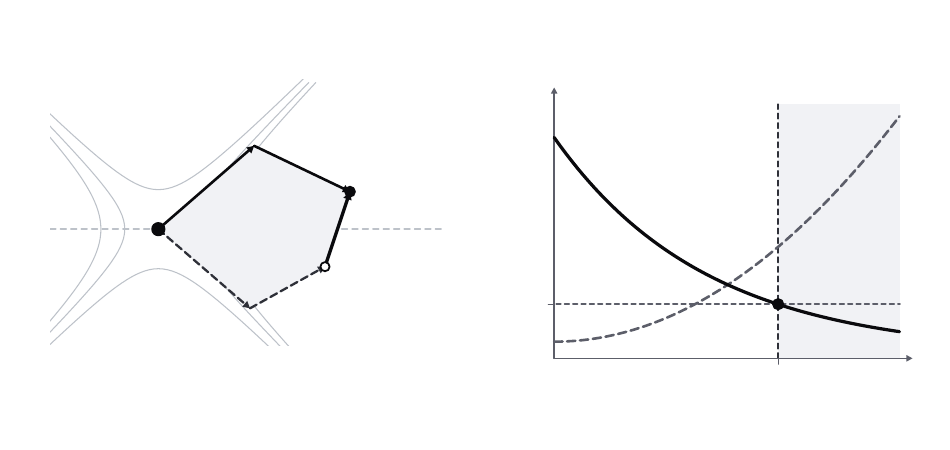}}%
    \put(12.00,192.00){\parbox{212.00bp}{\centering \ptitle{a}{Mini-batch L\'evy holonomy}}}
    \put(28.00,113.00){\parbox{42.00bp}{\raggedleft \fsm{saddle}}}
    \put(82.00,130.00){\parbox{20.00bp}{\centering \fsmbf{$A$}}}
    \put(140.00,140.00){\parbox{20.00bp}{\centering \fsmbf{$B$}}}
    \put(82.00,72.00){\parbox{20.00bp}{\centering \fsm{$B$}}}
    \put(134.00,62.00){\parbox{20.00bp}{\centering \fsm{$A$}}}
    \put(169.00,100.00){\parbox{56.00bp}{\raggedright \fsmbf{$[V_A,V_B]_{\mathrm{J}}$}}}
    \put(45.00,34.00){\parbox{118.00bp}{\centering \fsm{$\tfrac{1}{2}(g_A\!+\!g_B)=0$}}}
    \put(34.00,9.00){\parbox{168.00bp}{\centering \axlbl{Parameter slice}}}
    \put(243.00,192.00){\parbox{214.00bp}{\centering \ptitle{b}{Finite-window margin quenching}}}
    \put(238.00,52.00){\rotatebox{90}{\parbox{110.00bp}{\centering \axlbl{Gradient energy}}}}
    \put(379.52,140.00){\parbox{34.00bp}{\raggedright \fsm{MSE}}}
    \put(304.08,113.82){\parbox{78.00bp}{\raggedright \fsmbf{$\psi_{\mathrm{quench}}(M)$}}}
    \put(373.76,88.00){\parbox{58.00bp}{\centering \fsm{quenched}}}
    \put(372.76,76.00){\parbox{60.00bp}{\centering \fsm{$M\!\ge\!M_{\mathrm{cap}}$}}}
    \put(233.00,66.50){\parbox{28.00bp}{\raggedleft \fsm{$\varepsilon_{\mathrm{cap}}$}}}
    \put(355.52,28.00){\parbox{36.00bp}{\centering \fsm{$M_{\mathrm{cap}}$}}}
    \put(266.00,9.00){\parbox{168.00bp}{\centering \axlbl{Margin $M$}}}%
  \end{picture}\hss}\vss}%
\endgroup

%% file: chapters/ch14_cross_hessian_spectral_depth/index.tex
\section{Cross-Hessian Hinges}\label{sec:hinge-optimize}

Mini-batch CE-SGD observes only unordered pairs $(x_i, y_i)$ without querying graph affinities $W_{ij}$, computing per-sample discrete-jet parameter gradients $g_i$ across $D := L + 1$ trainable stages ($0$-based maps $W_0, \dots, W_L$, matching Chapter~\ref{sec:antilazy-ratchet-metric}'s $A_1, \dots, A_L$ and $W_{\mathrm{out}}$). Section~\ref{sec:hinge-master} resolves how unordered gradients couple to hidden Data Laplacians $\Delta_U$ via the Cross-Hessian Hinge $M$ (Theorem~\ref{thm:hinge-master}); Section~\ref{sec:hinge-depth} proves that superlinear mode clamping (Theorem~\ref{thm:hinge-depth}) and compact spatial gating in $d \ge 2$ (Theorem~\ref{thm:hinge-spatial-gating}) both require $L \ge 2$ hidden layers ($D \ge 3$); and Section~\ref{sec:hinge-multilayer-ceiling} derives the plain-network Laplacian distortion ceiling $L_{\max}$ (Theorem~\ref{thm:hinge-depth-ceiling}), handing off directly to Chapter~\ref{sec:antilazy-ratchet-metric}'s three complementary space--time closure pillars on equal footing (Section~\ref{sec:ch15-unfrozen-ratchet})---\textup{(i)}~autonomous multi-layer curved-wavelet epoch-partition closure from data-blind $\theta_0 \in \Omega_{\mathrm{good}}$ across general $(N, C)$, biased depth-$L$ stacks, and $\JMk{k_*}^{\mathrm{qm}}(\varepsilon_{\mathrm{dip}})$ (Theorem~\ref{thm:ch10-autonomous-m2-cesgd}), \textup{(ii)}~unfrozen $1 : 1$ equal-rate homogeneous $\JMk{3}$ and $(h_{\mathrm{jet}}, h_{\mathrm{back}})$-decoupled bilateral-cone closure with the sharp $(1 + \Lambda_{\mathrm{goal}})^{-2}$ bounded-activation ceiling (Main Theorem~I, Theorem~\ref{thm:ch15-unfrozen-euler-ratchet}), and \textup{(iii)}~autonomous $2^P \to C$ zero-centroid second-jet folding and Era-$1 \to 2$ coarse-to-fine quenching (Main Theorem~II, Theorem~\ref{thm:ch15-multimodal-power-folding})---and onward to Chapter~\ref{sec:ratchet-enclosure-chapter}'s Ratchet Enclosure. In Section~\ref{sec:intro-glossary}'s epistemic taxonomy, Theorems~\ref{thm:hinge-master}, \ref{thm:hinge-depth}, and~\ref{thm:hinge-spatial-gating} are \textbf{[Local Normal Form]} identities, Proposition~\ref{prop:hinge-transport-residual} and Supporting Lemma~\ref{thm:hinge-permeability-ratio} are \textbf{[Unconditional Identity]} laws, and Theorem~\ref{thm:hinge-depth-ceiling} is a \textbf{[Conditional Regime Dynamics]} law (Appendix~\ref{app:proofs}).

\input{chapters/ch14_cross_hessian_spectral_depth/s02_cross_hessian_hinge_and_nogo}
\input{chapters/ch14_cross_hessian_spectral_depth/s03_three_layer_gating_and_diagonal_blindness}
\input{chapters/ch14_cross_hessian_spectral_depth/s04_bare_depth_ceiling_and_trunk_cancellation}

%% file: chapters/ch14_cross_hessian_spectral_depth/s02_cross_hessian_hinge_and_nogo.tex
\subsection{The Cross-Hessian Hinge}
\label{sec:hinge-master}
\label{sec:hinge-filtering}

Although mini-batch SGD never receives an explicit graph or affinity matrix $W_{ij}$, nearby inputs $(x_i, x_j)$ lying in the same pure-label valley $U = \{(x_i, y_i)\}_{i=1}^n$ (with symmetric observer-side affinities $W_{ij} \ge 0$, degrees $D_{ii} = \sum_j W_{ij}$, Laplacian $\Delta_U := D - W$, weights $p_i \ge 0$ summing to~$1$, distances $d_{ij} \ge 0$, and kink-jump bounds $J_{ij} \ge 0$) pass through nearly the same active hidden units and therefore generate nearly identical parameter gradients $(g_i, g_j)$. The mixed input--parameter difference operator---the \emph{Cross-Hessian Hinge} $M$---measures this shared response directly, ensuring that batch gradient averages reinforce valley-coherent directions and damp rapid intra-valley oscillation without ever querying $W_{ij}$.

\begin{definition}[Cross-Hessian Split and Kron Reduction]
\label{def:cross-hessian-valley}
For $\mathcal{L}(\theta, x, y) = \ell(\Phi_\theta(x), y)$ with linear finite-stencil operators $D_\theta\Phi : E \to \hat{Y}$, $D_x\Phi : X \to \hat{Y}$, bilinear mixed operator $D_x D_\theta\Phi : E \times X \to \hat{Y}$, and loss pairings $D_{\hat{y}}\ell, D_{\hat{y}}^2\ell$:
\begin{enumerate}[label=\textup{(\arabic*)},leftmargin=2em,itemsep=1pt]
  \item \emph{Cross-Hessian split:} With $G_\theta(u, u) := D_{\hat{y}}^2\ell(D_\theta\Phi\,u, D_\theta\Phi\,u)$, decompose $M(u, v) := \langle u, M v\rangle_E$ as
  \begin{equation}
    M(u, v) \;:=\; \underbrace{D_{\hat{y}}^2\ell(D_\theta \Phi\, u, D_x \Phi\, v)}_{M_{\mathrm{GN}}(u, v)} \;+\; \underbrace{D_{\hat{y}}\ell\bigl(D_x D_\theta \Phi(u, v)\bigr)}_{M_{\mathrm{mix}}(u, v)}.
    \label{eq:hinge-cross-decomp}
  \end{equation}
  \item \emph{Valley energies:} Set $\mathrm{Var}_{p_U}(g) := \sum_i p_i\|g_i - \sum_j p_j g_j\|^2$, $\mathcal{E}_{\Delta_U}(g) := \frac{1}{2}\sum_{i,j} W_{ij}\|g_i - g_j\|^2$, $\mathcal{E}_x := \frac{1}{2}\sum_{i,j} W_{ij} d_{ij}^2$, and $\mathcal{E}_J := \frac{1}{2}\sum_{i,j} W_{ij} J_{ij}^2$, with Poincar\'e constant $\lambda_{\mathrm{in}} > 0$ obeying $\lambda_{\mathrm{in}}\mathrm{Var}_{p_U}(g) \le \mathcal{E}_{\Delta_U}(g)$ \cite{belkin-niyogi-2003}.
  \item \emph{Kron reduction:} Across $U = B \sqcup I$ with $\Delta_U = \bigl(\begin{smallmatrix}\Delta_{BB} & \Delta_{BI} \\ \Delta_{IB} & \Delta_{II}\end{smallmatrix}\bigr)$ ($\Delta_{II} \succ 0$), set $\hat{g}_I := -\Delta_{II}^{-1}\Delta_{IB} g_B$ and $\Delta_U^{\mathrm{eff}} := \Delta_{BB} - \Delta_{BI}\Delta_{II}^{-1}\Delta_{IB}$ \cite{dorfler-bullo-2013}.
\end{enumerate}
\end{definition}

\begin{theorem}[Cross-Hessian Hinge]
\label{thm:hinge-master}
Under Definition~\ref{def:cross-hessian-valley} with $\lambda_{\mathrm{in}} > 0$ and $\Delta_{II} \succ 0$:
\leavevmode
\begin{enumerate}[label=\textup{(\arabic*)},leftmargin=2em,itemsep=1pt]
  \item \emph{Poincar\'e--Cross-Hessian compression:} If $\|g_i - g_j\| \le M_{\mathrm{tan}} d_{ij} + \Lambda_y\|y_i - y_j\| + J_{ij}$ ($\Lambda_y \ge 0$) on valley edges, then $\mathrm{Var}_{p_U}(g) \le \frac{3}{\lambda_{\mathrm{in}}}\bigl(M_{\mathrm{tan}}^2\mathcal{E}_x + \Lambda_y^2\mathcal{E}_{\Delta_U}(y) + \mathcal{E}_J\bigr)$ (sharpening to $\frac{M_{\mathrm{tan}}^2}{\lambda_{\mathrm{in}}}\mathcal{E}_x$ when $\Lambda_y = J_{ij} = 0$).
  \item \emph{Gauss--Newton range containment:} If $D_{\hat{y}}^2\ell \succeq 0$, then $\ker G_\theta \subseteq \ker M_{\mathrm{GN}}^\top$ ($\mathrm{ran}(M) \subseteq \mathrm{ran}(G_\theta)$ when $D_{\hat{y}}\ell = 0$).
  \item \emph{Kron Schur floor:} $\mathcal{E}_{\Delta_U}(g_B, g_I) = \mathcal{E}_{\Delta_U^{\mathrm{eff}}}(g_B) + \langle g_I - \hat{g}_I, \Delta_{II}(g_I - \hat{g}_I)\rangle \ge \mathcal{E}_{\Delta_U^{\mathrm{eff}}}(g_B)$.
\end{enumerate}
\end{theorem}

The three parts of Theorem~\ref{thm:hinge-master} explain how valley geometry guides unordered SGD updates. Part~\textup{(1)} converts the valley spectral gap $\lambda_{\mathrm{in}} > 0$ into a direct cap on within-valley gradient scatter $\mathrm{Var}_{p_U}(g)$. Part~\textup{(2)} shows that whenever outer residuals quench ($D_{\hat{y}}\ell = 0$, killing $M_{\mathrm{mix}}$), input-induced gradient variation $M_{\mathrm{GN}}$ stays confined to the active Gauss--Newton range $\mathrm{ran}(G_\theta)$ and cannot wake dormant kernel fibers. Part~\textup{(3)} eliminates interior valley points $I$ against boundary anchors $B$ by the same Schur complement ($\Delta_U^{\mathrm{eff}}$) used on parameter Gram matrices in Part~III, showing that boundary gradients fix the minimum-energy harmonic interpolation across the valley interior.

%% file: chapters/ch14_cross_hessian_spectral_depth/s03_three_layer_gating_and_diagonal_blindness.tex
\subsection{Three-Layer Gating and Mode Clamping}
\label{sec:hinge-depth}

A shallow two-layer network ($D = 2$ weight matrices, $L = 1$ hidden layer) is already a universal static approximator \cite{pinkus-1999}, yet three weight layers ($D \ge 3$, $L \ge 2$) change both optimization dynamics and spatial geometry qualitatively \cite{arXiv:1512.03965}. At $D = 2$, competing modes grow at fixed power ratios so secondary modes leak macroscopically before the primary mode saturates, and single-layer half-space ridges extend to infinity rather than enclosing a bounded region of $\mathbb{R}^d$ ($d \ge 2$). Adding a second hidden layer ($D \ge 3$, $L \ge 2$) makes discrete mode growth superlinear---clamping slower modes automatically while the leading mode rises---and lets intersecting ridges carve a localized spatial gate below the readout head so local valley structure can be fitted without global crosstalk. Track $u_k(t + 1) = u_k(t) + \eta c_k u_k(t)^{D-1}$ ($u_k(0) = u_{\mathrm{init}} \in (0, \Gamma)$, $0 < c_1 < c_0$, $\rho := c_1/c_0 \in (0, 1)$, $\eta > 0$, $\rho_{\mathrm{disc}} := \ln(1 + \eta c_1)/\ln(1 + \eta c_0) \in (\rho, 1)$, and $p := D - 2 = L - 1 \ge 1$, $T_* := (p c_0 u_{\mathrm{init}}^p)^{-1}$ for $D \ge 3$). For spatial gating in $d \ge 2$ on $\Phi = g \circ h$ over $\mathcal{X} = \{x_i\}$ ($p_U := \sum_{x_i \in U} p_i < 1$), let fixed-stencil $J_h(x_i)$ satisfy $\|J_h(x_i)\|_{\mathrm{op}} \le 1$ on $U$, $J_h(x_i) = 0$ off $U$, and \emph{non-separable localization} (either $h$ or $J_h$ has nonempty compact support in $\mathbb{R}^d$, or some $x_0 \in U \cap \mathrm{conv}(\mathcal{X} \setminus U)$ obeys $J_h(x_0) \neq 0$, resp.\ $h(x_0) > \max_{\mathcal{X}\setminus U} h$).

\begin{theorem}[Superlinear Mode Clamping at $D \ge 3$]
\label{thm:hinge-depth}
Along the discrete recurrence above:
\leavevmode
\begin{enumerate}[label=\textup{(\arabic*)},leftmargin=2em,itemsep=1pt]
  \item \emph{Two-layer leakage ($D = 2, L = 1$):} At the first step $t_0 \ge 1$ with $u_0(t_0) \ge \Gamma$, rational $\rho = p/q \in (0, 1) \cap \mathbb{Q}$ obeys $u_1(t_0)^q > \Gamma^p u_{\mathrm{init}}^{q-p}$, and real $\rho \in (0, 1)$ obeys $u_1(t_0) \ge \Gamma^{\rho_{\mathrm{disc}}} u_{\mathrm{init}}^{1-\rho_{\mathrm{disc}}} > \Gamma^\rho u_{\mathrm{init}}^{1-\rho}$.
  \item \emph{Superlinear clamp ($D \ge 3, L \ge 2$):} Inverse-power telescoping $0 < u_k(t)^{-p} - u_k(t+1)^{-p} \le p\eta c_k$ clamps $u_1(t) \le (1 - \rho)^{-1/p} u_{\mathrm{init}}$ across all $0 \le \eta t < T_*$.
\end{enumerate}
\end{theorem}

\begin{figure}[ht]
\centering
\resizebox{\textwidth}{!}{\input{figures/fig11_hinge_and_depth_ceiling.tex}}
\caption{Spatial valley gating and bare depth ceilings: \textbf{(a)}~an $L = 2$ compact spatial gate ($J_h = 0$ off $U$) frees weight layer $D = 3$ to fit local structure (Theorem~\ref{thm:hinge-spatial-gating}); \textbf{(b)}~Laplacian distortion $\rho_{\mathrm{dist}}(L)$ across depth $L$, contrasting plain MLP/CNN ceilings $L_{\max}$ against skipped residual hierarchies (Theorem~\ref{thm:hinge-depth-ceiling}).}
\label{fig:hinge-depth-ceiling}
\end{figure}
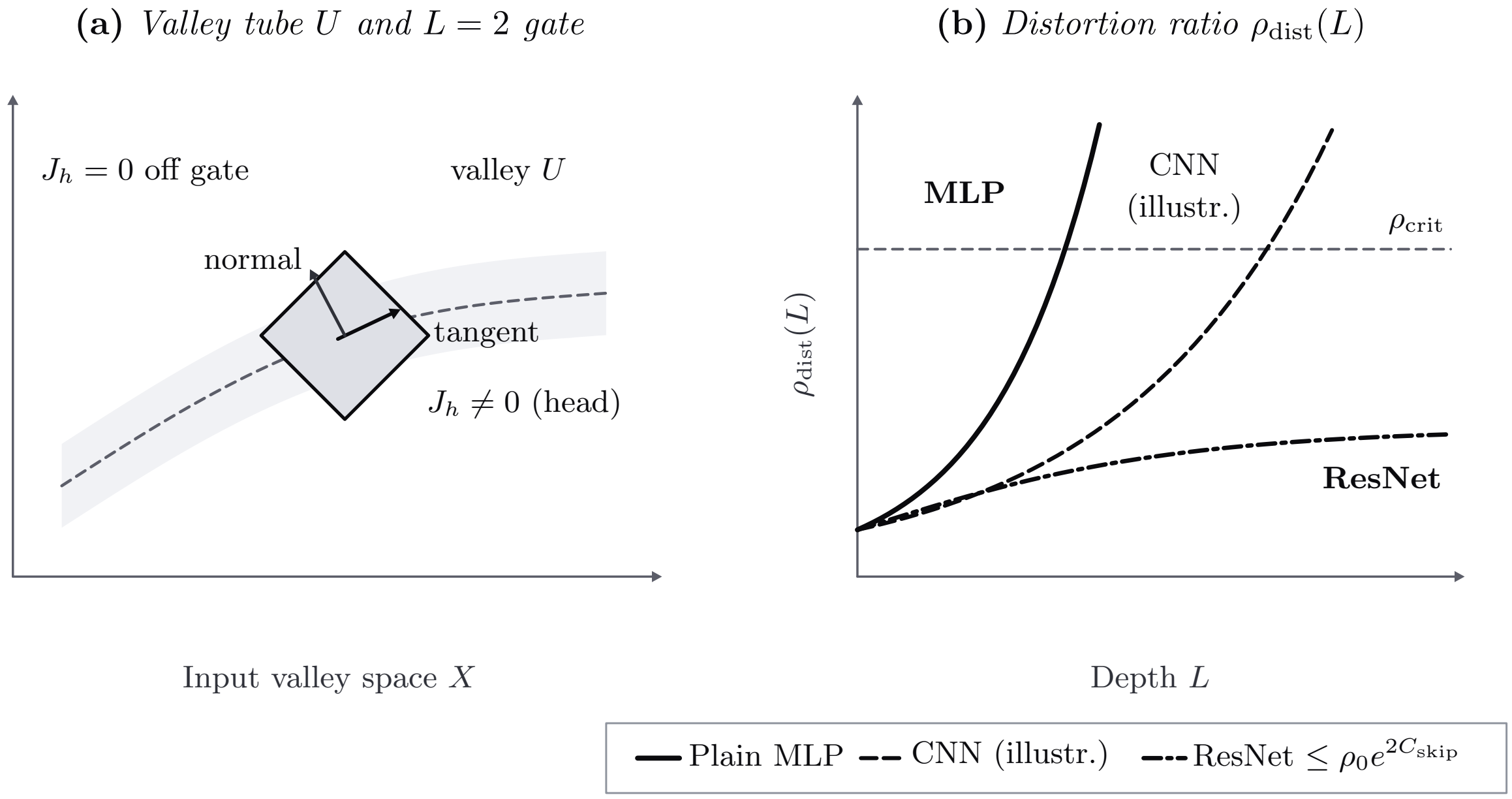

\begin{theorem}[Head-Block Spatial Gating in $d \ge 2$]
\label{thm:hinge-spatial-gating}
Under the composite gating setup on $\mathbb{R}^d$ ($d \ge 2$, Figure~\ref{fig:hinge-depth-ceiling}(a)):
\leavevmode
\begin{enumerate}[label=\textup{(\arabic*)},leftmargin=2em,itemsep=1pt]
  \item \emph{$L = 1$ obstruction:} No $L = 1$ ridge trunk with half-line/$\mathbb{R}$ active region, monotone ridge, nonnegative convex-cone sum, or linearly mixed $\mathrm{ReLU}$/$\tanh$ map $V\sigma(Wx + b)$ satisfies localization; spatial gating below a head $g$ requires $L \ge 2$ ($D \ge 3$).
  \item \emph{Head-block compression:} If $J_h(x_i)$ activates at most $d_U < d$ rows of $M_g(h(x_i))$ whose active columns obey $\|c_{i,k}\|_2 \le M_{\mathrm{head}}$, then $\sum_i p_i\|M_g(h(x_i))J_h(x_i)\|_F^2 \le p_U d_U M_{\mathrm{head}}^2$.
\end{enumerate}
\end{theorem}

The clamping contrast in Theorem~\ref{thm:hinge-depth} is numerically stark: at $D = 3$ ($p = 1$) with rate ratio $\rho = c_1/c_0 = \frac{1}{2}$, the secondary mode satisfies $u_1(t) \le 2\,u_{\mathrm{init}}$ and never even doubles over the entire horizon on which the primary mode $u_0(t)$ grows arbitrarily large, whereas at $D = 2$ ($L = 1$) $u_1$ scales unboundedly as $\Gamma^{\rho_{\mathrm{disc}}}$. Spatially, Theorem~\ref{thm:hinge-spatial-gating} shows that two hidden layers ($L \ge 2$) let a network switch off $J_h(x_i) = 0$ outside a bounded valley $U$, reducing head sensitivity by the valley mass $p_U < 1$ and active local dimension $d_U < d$.

%% file: figures/fig11_hinge_and_depth_ceiling.tex
\begingroup
\linespread{1.0}\selectfont\normalfont\normalsize
\setlength{\unitlength}{1pt}%
\setlength{\parindent}{0pt}%
\definecolor{ink}{rgb}{0.04,0.04,0.05}%
\definecolor{slate}{rgb}{0.18,0.19,0.22}%
\definecolor{muted}{rgb}{0.24,0.25,0.28}%
\providecommand{\partsc}[1]{}\renewcommand{\partsc}[1]{{\small\color{slate}P{\scriptsize\kern0.05em A\kern0.05em R\kern0.05em T}~#1}}%
\providecommand{\partch}[1]{}\renewcommand{\partch}[1]{{\scalebox{0.90}{\small\itshape\color{slate} #1}}}%
\providecommand{\partnm}[1]{}\renewcommand{\partnm}[1]{{\small\bfseries\color{ink} #1}}%
\providecommand{\ptitle}[2]{}\renewcommand{\ptitle}[2]{{\small\textbf{(#1)}\ \textit{#2}}}%
\providecommand{\flbl}[1]{}\renewcommand{\flbl}[1]{{\small #1}}%
\providecommand{\fbf}[1]{}\renewcommand{\fbf}[1]{{\small\bfseries #1}}%
\providecommand{\fit}[1]{}\renewcommand{\fit}[1]{{\scalebox{0.90}{\small\itshape\color{slate} #1}}}%
\providecommand{\axlbl}[1]{}\renewcommand{\axlbl}[1]{{\footnotesize\color{slate} #1}}%
\providecommand{\fsm}[1]{}\renewcommand{\fsm}[1]{{\footnotesize #1}}%
\providecommand{\fsmbf}[1]{}\renewcommand{\fsmbf}[1]{{\footnotesize\bfseries #1}}%
\vbox to 250.00bp{\hbox to 456.00bp{\color{ink}%
  \begin{picture}(456.00,250.00)(0,0)%
    \put(0,0){\includegraphics[width=456.00bp,height=250.00bp]{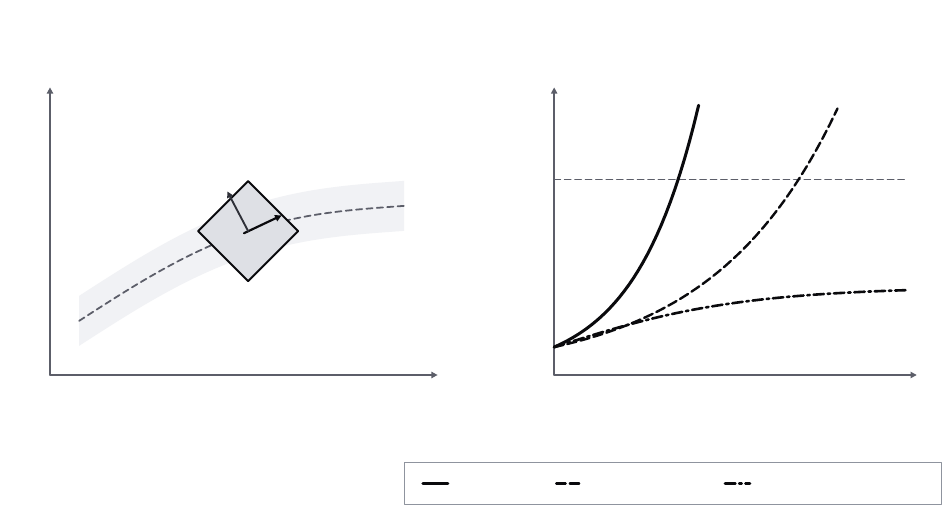}}%
    \put(12.00,226.00){\parbox{206.00bp}{\centering \ptitle{a}{Valley tube $U$ and $L=2$ gate}}}
    \put(143.12,117.06){\parbox{88.00bp}{\raggedright \fsm{$J_h \neq 0$ (head)}}}
    \put(63.12,159.06){\parbox{44.00bp}{\raggedleft \fsm{normal}}}
    \put(145.12,137.06){\parbox{48.00bp}{\raggedright \fsm{tangent}}}
    \put(32.00,184.00){\parbox{88.00bp}{\raggedright \fsm{$J_h = 0$ off gate}}}
    \put(150.00,184.00){\parbox{56.00bp}{\raggedright \fsm{valley $U$}}}
    \put(47.00,38.00){\parbox{136.00bp}{\centering \axlbl{Input valley space $X$}}}
    \put(248.00,226.00){\parbox{206.00bp}{\centering \ptitle{b}{Distortion ratio $\rho_{\mathrm{dist}}(L)$}}}
    \put(246.00,82.00){\rotatebox{90}{\parbox{110.00bp}{\centering \axlbl{$\rho_{\mathrm{dist}}(L)$}}}}
    \put(394.00,168.80){\parbox{42.00bp}{\raggedleft \fsm{$\rho_{\mathrm{crit}}$}}}
    \put(286.00,178.00){\parbox{44.00bp}{\raggedright \fsmbf{MLP}}}
    \put(338.00,179.00){\parbox{46.00bp}{\centering \fsm{CNN}\\[-1.5pt]\fsm{(illustr.)}}}
    \put(393.00,96.00){\parbox{42.00bp}{\raggedleft \fsmbf{ResNet}}}
    \put(291.00,38.00){\parbox{120.00bp}{\centering \axlbl{Depth $L$}}}
    \put(218.50,16.20){\parbox{46.00bp}{\raggedright \fsm{Plain MLP}}}
    \put(282.50,16.20){\parbox{58.00bp}{\raggedright \fsm{CNN (illustr.)}}}
    \put(363.50,16.20){\parbox{84.00bp}{\raggedright \fsm{ResNet $\le \rho_0 e^{2C_{\mathrm{skip}}}$}}}%
  \end{picture}\hss}\vss}%
\endgroup

%% file: chapters/ch14_cross_hessian_spectral_depth/s04_bare_depth_ceiling_and_trunk_cancellation.tex
\subsection{The Bare Depth Ceiling}
\label{sec:hinge-multilayer-ceiling}
\label{sec:hinge-vanilla-ratio}

Stacking plain unskipped layers cannot continue indefinitely: each plain transition compounds within-valley Dirichlet scatter relative to coherent signal, creating an explicit usable depth ceiling $L_{\max}$. At the same time, because valley distortion is a relative noise-to-signal ratio rather than an absolute operator norm, an unattenuated unit skip connection ($\alpha_{\mathrm{skip},\ell} = \beta_{\mathrm{skip},\ell} = 1$) carries the coherent trunk forward intact and bypasses $L_{\max}$ without shrinking residual branches by $1/L$ as Neural-ODE limits require. Coupling Cross-Hessian Dirichlet energy (Definition~\ref{def:cross-hessian-valley}) to redundant fiber tension $\tilde{\tau}_{k_V} = 1 + k_V\Delta\tau_V$ (Definition~\ref{def:redundancy-tension}) isolates the two scale-free ratios governing both laws (companion transport and skip-budget bounds appear in Proposition~\ref{prop:hinge-transport-residual} and Supporting Lemma~\ref{thm:hinge-permeability-ratio}, Appendix~\ref{app:proofs}).

\begin{definition}[Laplacian Distortion and Signal Permeability]
\label{def:distortion-permeability}
On $(U, W_{ij}, p_U)$ ($\lambda_{\mathrm{in}} > 0$) with representations $\{h_i^{(V)}\}_{i=1}^n$, edge energy $\mathcal{E}_x^{(V)} := \frac{1}{2}\sum_{i,j=1}^n W_{ij}\|h_i^{(V)} - h_j^{(V)}\|_2^2$, coherent signal $S^{(V)} > 0$, and $k_V$-copy fiber $v_V \neq 0$ (scatter $D_V \ge 0$), define for $0 < \rho_0 < \rho_{\mathrm{crit}}$ and $\alpha > 1$ ($L_{\max}(0, \rho_{\mathrm{crit}}, \alpha) := +\infty$):
\begin{enumerate}[label=\textup{(\arabic*)},leftmargin=2em,itemsep=1pt]
  \item \emph{Distortion and ceiling:} $\rho_{\mathrm{dist}}(V) := \frac{\mathcal{E}_x^{(V)}/\lambda_{\mathrm{in}}}{S^{(V)}}$ and $L_{\max}(\rho_0, \rho_{\mathrm{crit}}, \alpha) := \frac{\log(\rho_{\mathrm{crit}}/\rho_0)}{\log\alpha}$.
  \item \emph{Fiber signal permeability:} $p_V := \frac{\|v_V\|^2/k_V}{\|v_V\|^2/k_V + D_V} = \tilde{\tau}_{k_V}^{-1} \in (0, 1]$.
\end{enumerate}
\end{definition}

\begin{theorem}[Laplacian Distortion Ceiling]
\label{thm:hinge-depth-ceiling}
Under Definition~\ref{def:distortion-permeability} with $0 < \rho_{\mathrm{dist}}(0) < \rho_{\mathrm{crit}}$:
\leavevmode
\begin{enumerate}[label=\textup{(\arabic*)},leftmargin=2em,itemsep=1pt]
  \item \emph{Plain-stack ceiling:} If $\rho_{\mathrm{dist}}(V+1) \ge \alpha_{\min}\rho_{\mathrm{dist}}(V)$ ($\alpha_{\min} > 1$), then $\rho_{\mathrm{dist}}(L) \le \rho_{\mathrm{crit}}$ enforces $L \le L_{\max}(\rho_{\mathrm{dist}}(0), \rho_{\mathrm{crit}}, \alpha_{\min})$.
  \item \emph{Equivariant CNN expansion:} For $1 < \alpha_{\mathrm{CNN}} < \alpha_{\mathrm{MLP}}$, $L_{\max}^{\mathrm{CNN}}/L_{\max}^{\mathrm{MLP}} = \frac{\log\alpha_{\mathrm{MLP}}}{\log\alpha_{\mathrm{CNN}}} > 1$.
\end{enumerate}
\end{theorem}

In Definition~\ref{def:distortion-permeability}, high fiber permeability $p_V = \tilde{\tau}_{k_V}^{-1}$ keeps per-layer distortion inflation $\alpha$ small; convolutional weight sharing ties translations into one coherent fiber, lowering $\alpha_{\mathrm{CNN}} < \alpha_{\mathrm{MLP}}$ and expanding the plain usable ceiling accordingly. Even better, because $\rho_{\mathrm{dist}}$ is a \emph{relative} noise-to-signal ratio, unattenuated unit-skip ResNets ($\alpha_{\mathrm{skip},\ell} = \beta_{\mathrm{skip},\ell} = 1$) bypass $L_{\max}$ across arbitrary depth without $1/L$ branch rescaling whenever coherent gain $\lambda_{\mathrm{coh}}$ exceeds transverse dispersion $c_{\mathrm{trans}}$ (Proposition~\ref{prop:ch16-wall2-eintra}).

\paragraph{Bibliographical notes.}
Stochastic approximation, gauge-invariant flatness, and SGD stability build on \cite{robbins1951stochastic,hochreiter-schmidhuber-1997,arXiv:1609.04836,arXiv:1703.04933,liang-poggio-rakhlin-stokes-2019,petzka-etal-2021,arXiv:2106.03812,wu-ma-e-2018,arXiv:1904.09080,arXiv:2103.00065}; Kron reduction, depth separations, and infinite-width propagation build on \cite{dorfler-bullo-2013,belkin-niyogi-2003,arXiv:1512.03965,arXiv:1709.02540,pinkus-1999,arXiv:1611.01232,arXiv:1711.04735,arXiv:2106.10165}.

%% file: chapters/ch15_spacetime_ratchet_closure/index.tex
\section{Space--Time Ratchet Closure}
\label{sec:antilazy-ratchet-metric}
\label{sec:coherent-dynamics}
\label{sec:antilazy-shortcuts-and-metrics}

We now unite Parts~I--III across both spatial depth $\ell \mapsto \ell + 1$ and epoch-partition CE-SGD training $e \mapsto e + 1$ ($[N] = \bigsqcup_{j=1}^K \mathcal{B}_{e,j}$, $K \ge 2$). Once training passes $t = 0$, upper operators $A_{\ell+1}(t)$ share optimization history with incoming representations $h_\ell(t)$, breaking Gaussian independence without any continuum limit ($\eta \to 0$, $m \to \infty$) or Leave-One-Out shadow network: along the shared $t = 0$ pullback frame $V_\ell$, spatial propagation strips high-frequency transverse noise while temporal updates integrate coherent outer products into rank-$r_{\mathrm{task}}$ shears $\mathcal{P}_\ell(U_{\mathrm{coh},\ell}(t)Q_{\ell-1}^\top)$. Section~\ref{sec:ratchet-bulk-closure} establishes the Spatial Ratchet Morphism (Theorem~\ref{prop:ch10-deep-closure-phase}); Section~\ref{sec:hinge-fa-bn} proves $(N, d, \varepsilon_{\mathrm{goal}}, \rho_{\mathrm{out}})$-free multi-hop Rademacher pullback concentration (Theorem~\ref{thm:hinge-fa-bn}); and Section~\ref{sec:ch15-unfrozen-ratchet} establishes three complementary space--time closure pillars on equal footing: \textup{(i)}~autonomous multi-layer curved-wavelet epoch-partition closure from data-blind $\theta_0 \in \Omega_{\mathrm{good}}$ across general $(N, C)$, biased depth-$L$ stacks, and $\JMk{k_*}^{\mathrm{qm}}(\varepsilon_{\mathrm{dip}})$ (Theorem~\ref{thm:ch10-autonomous-m2-cesgd}); \textup{(ii)}~unfrozen $1 : 1$ equal-rate homogeneous $\JMk{3}$ and $(h_{\mathrm{jet}}, h_{\mathrm{back}})$-decoupled bilateral-cone closure with the sharp $(1 + \Lambda_{\mathrm{goal}})^{-2}$ bounded-activation ceiling (\textbf{Main Theorem~I}, Theorem~\ref{thm:ch15-unfrozen-euler-ratchet}); and \textup{(iii)}~autonomous $2^P \to C$ zero-centroid second-jet folding and Era-$1 \to 2$ coarse-to-fine quenching (\textbf{Main Theorem~II}, Theorem~\ref{thm:ch15-multimodal-power-folding}), handing the stopped predictor $f_{\theta_{\tau_{\mathrm{ep}}}}$ directly to Chapter~\ref{sec:ratchet-enclosure-chapter}'s unseen-test Ratchet Enclosure.

In Section~\ref{sec:intro-glossary}'s epistemic taxonomy, Propositions~\ref{prop:ch15-spatial-snr-converse}\textup{(2)}, \ref{prop:ch15-step0-feedback-ignition}, and~\ref{prop:ch15-phase-zero-birth} and Lemma~\ref{lem:ch15-three-way-split-budget} are \textbf{[Unconditional Identity]} laws, whereas Theorem~\ref{prop:ch10-deep-closure-phase}, Proposition~\ref{prop:ch15-spatial-snr-converse}\textup{(1)}, Theorem~\ref{thm:hinge-fa-bn}, and Theorem~\ref{thm:ch15-unfrozen-euler-ratchet}\textup{(2)} belong to \textbf{[Conditional Regime Dynamics]} (with parts~\textup{(1)} and~\textup{(3)} of Theorem~\ref{thm:ch15-unfrozen-euler-ratchet} discharging the $2$-layer positively homogeneous $\JMk{3}$ trajectory from $t = 0$ and proving the unconditional step-ceiling converse); Theorems~\ref{thm:ch10-autonomous-m2-cesgd} and~\ref{thm:ch15-multimodal-power-folding} and Proposition~\ref{prop:ch15-non-vacuity-witness}\textup{(1)} deliver \textbf{[Full Trajectory Discharge]} (with Proposition~\ref{prop:ch15-non-vacuity-witness}\textup{(2)}'s secant-agreement ally under \textbf{[Conditional Regime Dynamics]}; Appendices~\ref{app:proofs}--\ref{app:lean-index}).

\input{chapters/ch15_spacetime_ratchet_closure/s01_spatial_ratchet_morphism_wavelet_silencing}
\input{chapters/ch15_spacetime_ratchet_closure/s02_temporal_ratchet_morphism_pullback_ignition}
\input{chapters/ch15_spacetime_ratchet_closure/s03_flagship_simultaneous_cesgd_closure}

%% file: chapters/ch15_spacetime_ratchet_closure/s01_spatial_ratchet_morphism_wavelet_silencing.tex
\subsection{The Spatial Ratchet}
\label{sec:ratchet-bulk-closure}

In a finite-width layer, a small fraction of pre-activations naturally wanders into the tails even at initialization, so imposing a width-uniform cap $\|z_\ell\|_\infty \le Z$ across all $m_\ell$ neurons fails immediately; past $t = 0$, shared gradient history also couples upper weights $A_{\ell+1}(t)$ with incoming features $h_\ell(t)$, ruling out Gaussian independence and Leave-One-Out cavity approximations. Neither device is needed. Markov's $\ell_2$ energy budget guarantees that the vast majority of units remain inside the active bulk $U = [m_\ell]\setminus S$ with at most a small outlier fraction $|S| < \rho_{\mathrm{out}} m_\ell$, while pulling the dual frame back along the flag subspace $\widetilde{\mathcal{S}}_{\ell,\mathrm{coh}}$ annihilates perpendicular scatter deterministically by matrix associativity (Theorem~\ref{thm:ch10-adjoint-annihilation}). Concretely, we assign each hidden stage $\ell$ ($m_\ell \ge 1$, rank $r = r_{\mathrm{task}} \ge 1$) a primal--dual $\mathrm{RatchetState}(m_\ell, r)$ via initial carrier pullback $V_j := W_{0,j+1}^\top V_{j+1}$ ($W_{0,j} := A_j(0)$) and $\ell_2$-Markov outlier excision $S := \{j \in [m_\ell] : |z_j| > Z_0\}$, active bulk $U := [m_\ell]\setminus S$, and outlier pairing $F_\ell^{(S)} := V_\ell^\top \Pi_S C_\ell$ (formalized with the spatial SNR converse in Definition~\ref{def:ch14-outlier-secant-div} and Proposition~\ref{prop:ch15-spatial-snr-converse}, Appendix~\ref{app:proofs}). Decompose evolved~\textup{(\textbf{M1})} carriers as $A_j(t) = W_{0,j} + \Delta_{\mathrm{res},j} + U_{\mathrm{coh},j} Q_j^\top$ ($Q_j^\top Q_j = I_{k_j}$) with sheared reference $W_j := W_{0,j} + U_{\mathrm{coh},j} Q_j^\top$, define the \emph{flag-pullback coherent subspace} $\widetilde{\mathcal{S}}_{\ell,\mathrm{coh}} := \mathrm{span}\bigl(\mathrm{col}(V_\ell) \cup \bigcup_{i=\ell}^L (W_{0,i}\cdots W_{0,\ell+1})^\top\mathrm{col}(Q_{i+1})\bigr)$, and split valley contrasts $H_\ell = H_{\ell,\mathrm{coh}} + H_{\ell,\perp}$ orthogonally onto $\widetilde{\mathcal{S}}_{\ell,\mathrm{coh}} \oplus \widetilde{\mathcal{S}}_{\ell,\mathrm{coh}}^\perp$ with $G_{\mathrm{coh}}(\ell) := H_{\ell,\mathrm{coh}}^\top H_{\ell,\mathrm{coh}}$ and $\mathcal{E}_\perp(\ell) := \|H_{\ell,\perp}\|_F^2$. For any block split $r = r_C + r_F$, let $A = \bigl(\begin{smallmatrix} A_{CC} & 0 \\ L_{FC} & A_{FF} \end{smallmatrix}\bigr)$ satisfy $A_{CC} G_{\mathrm{coh},CC}(\ell) A_{CC}^\top \succeq_{\mathrm{rel}} \rho_C G_{\mathrm{coh},CC}(\ell)$ and $A_{FF} S_F(G_{\mathrm{coh}}(\ell)) A_{FF}^\top \succeq_{\mathrm{rel}} \rho_F S_F(G_{\mathrm{coh}}(\ell))$ ($\rho_C, \rho_F > 0$, $\varepsilon \in [0, 1)$), and assume bulk weights obey $w(z_j) \ge d_0 > 0$ on $U$.

\begin{theorem}[Spatial Ratchet Morphism]\label{prop:ch10-deep-closure-phase}
Under Definitions~\ref{def:ratchet-metric-flow}, \ref{def:ch14-grassmannian-bundle}, and~\ref{def:ch14-outlier-secant-div}, let $\sigma \in \JMk{k_*}$ or $\sigma \in \JMk{k_*}^{\mathrm{qm}}(\varepsilon_{\mathrm{dip}})$ ($k_* \ge 2$,~\textup{(\textbf{M2})}) across $L \ge 1$, $m_\ell \ge 1$, and $r = r_{\mathrm{task}} \ge 1$. Assume $G_{\mathrm{coh}}(\ell) \succ 0$, $S_j(G_{\mathrm{coh}}(\ell + 1)) \ge \rho_{\mathrm{space},j}\,S_j(G_{\mathrm{coh}}(\ell))$ ($\rho_{\mathrm{space},j} > 0$, $j \in [r]$), and $\mathcal{E}_\perp(\ell + 1) \le \beta_{\mathrm{space}}\,\mathcal{E}_\perp(\ell)$ ($\beta_{\mathrm{space}} \ge 0$). Then:
\leavevmode
\begin{enumerate}[label=\textup{(\arabic*)},leftmargin=2.2em,itemsep=1pt]
  \item \emph{Morphism and zero-leak annihilation:} $S_\ell := (H_{\ell,\mathrm{coh}}, H_{\ell,\perp}, V_\ell, \mathcal{E}_\perp(\ell)) \in \mathrm{RatchetState}(m_\ell, r)$ and $\mathcal{F}_\ell := (W_{0,\ell+1}, (\rho_{\mathrm{space},1}, \dots, \rho_{\mathrm{space},r}), \beta_{\mathrm{space}}) : S_\ell \to S_{\ell+1}$ is a Discrete Ratchet Flow morphism obeying $V_{L+1}^\top(W_{L+1}\cdots W_{\ell+1})H_{\ell,\perp} = 0_{r \times r}$ (with zero upper cap on $\|U_{\mathrm{coh},j}\|_{\mathrm{op}}$) and $\det G_{\mathrm{coh}}(\ell + 1) \ge \bigl(\prod_{j=1}^r \rho_{\mathrm{space},j}\bigr)\det G_{\mathrm{coh}}(\ell)$.
  \item \emph{Block-$(r_C, r_F)$ Borel--Schur transfer:} Under $G_{\mathrm{coh}}(\ell + 1) \succeq_{\mathrm{rel}} (1 - \varepsilon) A G_{\mathrm{coh}}(\ell) A^\top$, $G_{\mathrm{coh},CC}(\ell + 1) \succeq_{\mathrm{rel}} (1 - \varepsilon) A_{CC} G_{\mathrm{coh},CC}(\ell) A_{CC}^\top$ and $S_F(G_{\mathrm{coh}}(\ell + 1)) \succeq_{\mathrm{rel}} (1 - \varepsilon) A_{FF} S_F(G_{\mathrm{coh}}(\ell)) A_{FF}^\top$, giving $\det G_{\mathrm{coh}}(\ell + 1) \ge (\rho_C(1 - \varepsilon))^{r_C}(\rho_F(1 - \varepsilon))^{r_F}\det G_{\mathrm{coh}}(\ell)$.
  \item \emph{Active-bulk Matrix AM--GM restriction:} Markov's bound $|S|\,Z_0^2 \le \|z\|_2^2$ restricts~\eqref{eq:matrix-amgm-floor} (Theorem~\ref{prop:ch10-matrix-amgm-and-pinching}\textup{(1)}) to $U = [m_\ell]\setminus S$ with floor $d_0 > 0$ and pairing determinant $|\det(F_\ell - F_\ell^{(S)})|$.
\end{enumerate}
\end{theorem}

Theorem~\ref{prop:ch10-deep-closure-phase} gives explicit finite-cutoff sufficient conditions under which each hidden layer acts as a Ratchet Flow morphism without assuming an $\ell_\infty$ pre-activation cap: excising the sparse Markov outlier set $S$ replaces the full pairing $F_\ell$ by the bulk pairing $F_\ell - F_\ell^{(S)}$, keeping the Matrix AM--GM floor strictly open as long as outlier energy stays subordinate to the coherent bulk. Section~\ref{sec:hinge-fa-bn} next certifies that data-blind Rademacher initialization satisfies both bulk coercivity and uniform outlier subordination from $t = 0$.

%% file: chapters/ch15_spacetime_ratchet_closure/s02_temporal_ratchet_morphism_pullback_ignition.tex
\subsection{Pullback Ignition from Randomness}
\label{sec:hinge-fa-bn}
\label{sec:ratchet-unified-closure}

Even though data-blind Rademacher weights know nothing about the task at $t = 0$, pulling centered class residuals back through the initial transpose chain $A_L(0)^\top \cdots A_{\ell+1}(0)^\top$ immediately imprints an antipodal task frame onto every hidden layer, and one gradient step rotates random Feedback Alignment constructively toward Jacobian-aligned backpropagation (Proposition~\ref{prop:ch15-step0-feedback-ignition}, Appendix~\ref{app:proofs}). Controlling arbitrary outlier subsets $|S| \le \rho_{\mathrm{out}} m_\ell$ along that chain also avoids a familiar combinatorics pitfall: relaxing $\binom{m}{|S|}$ to a continuous power-set entropy inflates the width threshold spuriously as $\rho_{\mathrm{out}}^{-1} \to \infty$, whereas integer subset-cardinality truncation ($|S| \in \mathbb{N}$) forces $S = \emptyset$ whenever $\rho_{\mathrm{out}} m < 1$ (e.g., at $\rho_{\mathrm{out}} = 0.01$ and $m = 50$, $\rho_{\mathrm{out}} m = 0.5 < 1$ yields $|S| = 0$ identically) and guarantees $m \ge 1/\rho_{\mathrm{out}}$ whenever $|S| \ge 1$, removing $\rho_{\mathrm{out}}$ from the critical width $m_*$ completely (while Phase~I's active-bulk budget constrains $\rho_{\mathrm{out}}$ separately via $\mathcal{H}_{\mathrm{sub}}(\rho_{\mathrm{out}})$). Fix $\delta \in (0, 1)$, $\rho_{\mathrm{out}} \in (0, 1]$, depth $L = k + 2 \ge 2$ ($k \ge 0$), $C \ge 2$ ($r_{\mathrm{task}} = C - 1 \ge 1$), and subset-entropy density $\mathcal{H}_{\mathrm{sub}}(\rho) := \rho(1 + \log(1/\rho))$. Discrete integer subset-cardinality truncation ($S = \emptyset$ when $\rho_{\mathrm{out}} m < 1$, and $m \ge 1/\rho_{\mathrm{out}}$ otherwise) eliminates $\rho_{\mathrm{out}}$ completely from the $(N, d, \varepsilon_{\mathrm{goal}}, \rho_{\mathrm{out}})$-free critical width $m_*(k, 1, \delta) := m_{\mathrm{hop}}(k, \delta)$ and $m_*(k, r_{\mathrm{task}}, \delta) := \max\bigl(m_{\mathrm{hop}}(k, \frac{\delta}{2 r_{\mathrm{task}}}), m_{\mathrm{pair}}(k, r_{\mathrm{task}}, \delta)\bigr)$ ($r_{\mathrm{task}} \ge 2$), scaling quasi-linearly in $L$ as $O\bigl((k+1)r_{\mathrm{task}}^2\log\frac{(k+1)r_{\mathrm{task}}}{\delta} + ((k+1)/\delta)^{2/3}\bigr)$ (exact integers in Appendix~\ref{app:proofs}). Consider the data-blind i.i.d.\ Rademacher ensemble across $k + 1$ hidden operators $\mathcal{L}_\ell(\theta_\ell(0))$ (scale $\sigma_{\mathrm{hid}}/\sqrt{m_\ell}$, input $W_1(0) \in \{\pm\sigma_1/\sqrt{d}\}^{m_1 \times d}$), centered readout $P_C W_{\mathrm{out}}(0) = B_C W_3(0)$ ($B_C^\top B_C = I_{r_{\mathrm{task}}}$, $W_3(0) \in \{\pm\sigma_{\mathrm{out}}/\sqrt{m_L}\}^{r_{\mathrm{task}} \times m_L}$), carriers $A_\ell(0) = \mathcal{L}_\ell(\theta_\ell(0)) + S_\ell^{\mathrm{fix}}$, and multi-hop pullback vectors $v_{\ell,a}$ ($a \in [r_{\mathrm{task}}]$) with Gram matrix $(G_\ell)_{ab} := \langle v_{\ell,a}, v_{\ell,b}\rangle$.

\begin{theorem}[Multi-Hop Rademacher Pullback Concentration]\label{thm:hinge-fa-bn}
Under the data-blind i.i.d.\ Rademacher ensemble above with width $m_\ell = m \ge m_*(k, r_{\mathrm{task}}, \delta)$ (extending to rectangular $m_\ell \ge m_*$), with probability at least $1 - \delta$ simultaneously across all hops $\ell \in \{0, \dots, k + 1\}$ and every subset $|S| \le \rho_{\mathrm{out}} m_\ell$:
\begin{align*}
  \tfrac{1}{2}\sigma_{\mathrm{hid}}^{2(k+1-\ell)}\sigma_{\mathrm{out}}^2 &\;\le\; \|v_{\ell,a}\|_2^2 \;\le\; \tfrac{3}{2}\sigma_{\mathrm{hid}}^{2(k+1-\ell)}\sigma_{\mathrm{out}}^2,
  & |\langle v_{\ell,a}, v_{\ell,b}\rangle| &\;\le\; \frac{\sigma_{\mathrm{hid}}^{2(k+1-\ell)}\sigma_{\mathrm{out}}^2}{6 r_{\mathrm{task}}}\;(a \neq b), \\
  \|\mathcal{L}_\ell(\theta_\ell(0))\|_{\mathrm{op}} &\;\le\; 4\sigma_{\mathrm{hid}}\max\!\Bigl(1,\sqrt{\frac{m_{\ell-1}}{m_\ell}}\Bigr),
  & \sum_{j \in S} v_{\ell,a,j}^2 &\;\le\; 33\,\mathcal{H}_{\mathrm{sub}}(\rho_{\mathrm{out}})\,\sigma_{\mathrm{hid}}^{2(k+1-\ell)}\sigma_{\mathrm{out}}^2,
\end{align*}
with $\|A_\ell(0)\|_{\mathrm{op}} \le 4\sigma_{\mathrm{hid}}\max(1, \sqrt{m_{\ell-1}/m_\ell}) + \|S_\ell^{\mathrm{fix}}\|_{\mathrm{op}}$, $G_\ell \succeq \frac{1}{3}\sigma_{\mathrm{hid}}^{2(k+1-\ell)}\sigma_{\mathrm{out}}^2 I_{r_{\mathrm{task}}}$, and $\det G_\ell \ge \bigl(\frac{1}{3}\sigma_{\mathrm{hid}}^{2(k+1-\ell)}\sigma_{\mathrm{out}}^2\bigr)^{r_{\mathrm{task}}}$.
\end{theorem}

The four simultaneous bounds in Theorem~\ref{thm:hinge-fa-bn} supply the exact $t = 0$ launchpad $\Omega_{\mathrm{good}}$ for multi-layer training: every backpropagated class axis $v_{\ell,a}$ retains norm within $[\frac{1}{2}, \frac{3}{2}]$ of its nominal scale, distinct class axes stay nearly orthogonal ($\le \frac{1}{6 r_{\mathrm{task}}}$) so $G_\ell \succ 0$ is well conditioned, random carrier norms stay bounded by $4\sigma_{\mathrm{hid}}$, and any $\rho_{\mathrm{out}}$-sparse outlier subset captures at most $33\,\mathcal{H}_{\mathrm{sub}}(\rho_{\mathrm{out}})$ of the dual energy.

%% file: chapters/ch15_spacetime_ratchet_closure/s03_flagship_simultaneous_cesgd_closure.tex
\subsection{Main Theorems: Space--Time Ratchet Closure and Multimodal Folding}
\label{sec:ratchet-autonomous-structural}
\label{sec:ch15-unfrozen-ratchet}

Fix a dataset $\mathcal{X}_N = \{(x_s, y_s)\}_{s=1}^N$ ($N \ge C \ge 2$, $r_{\mathrm{task}} := C - 1 \ge 1$, valley weights $\pi_c = |I_c|/N \ge \pi_{\min} > 0$, centered class projector $P_C := I_C - \frac{1}{C}\mathbf{1}_C\mathbf{1}_C^\top$, valley contrast matrix $X_{\mathrm{val}} := \frac{1}{N}X^\top U_\mu$) on an RMS-normalized depth-$L$~\textup{(\textbf{M1})+(\textbf{M2})} stack ($z_\ell = m_\ell^{1/2}(\tilde{A}_\ell\hat{h}_{\ell-1} + \tilde{b}_\ell)$, $\hat{h}_\ell = \alpha_{\mathrm{skip},\ell}\hat{h}_{\ell-1} + \beta_{\mathrm{skip},\ell} m_\ell^{-1/2}\sigma(z_\ell)$, $\bar{f}_\theta = P_C(\tilde{W}_{\mathrm{out}}\hat{h}_L + b_{\mathrm{out}})$ under~\textup{(\textbf{H-DC2})} bias initialization; full calibration in \hyperref[sec:app-ch15-calibration]{Appendix~\ref{app:proofs}}). At each epoch $e \ge 0$, any without-replacement partition $[N] = \bigsqcup_{j=1}^K \mathcal{B}_{e,j}$ ($K \ge 2$, $w_{e,j} := |\mathcal{B}_{e,j}|/N$) steps every parameter block from $\theta_{e,0} := \theta_e$ to $\theta_{e+1} := \theta_{e,K}$ via either the exact binary gate $\mathbf{1}_{z > 0} \in \{0, 1\}$ on bias-free $2$-layer positively homogeneous $\JMk{3}$ rectifiers (Main Theorem~I\textup{(1)}, coinciding with $\bar{S}_{\mathrm{sym},\phi_+,h_{\mathrm{back}}}$ on chambers $|z| > h_{\mathrm{back}}$) or finite-interval width-$2h_{\mathrm{back}}$ symmetric-secant backward transport $\bar{S}_{\mathrm{sym},\sigma,h_{\mathrm{back}}}(z) = (\sigma(z + h_{\mathrm{back}}) - \sigma(z - h_{\mathrm{back}}))/(2h_{\mathrm{back}})$ ($\sigma(z') - \sigma(z) = \bar{S}_{\mathrm{sym},\sigma,h_{\mathrm{back}}}(z)\Delta z + \mathrm{Carry}_\sigma(z, z')$, coinciding with $\mathbf{1}_{z > 0}$ on kink-free chambers $|z| > h_{\mathrm{back}}$ and engaging $1$-cochain interval evaluation across kinks or non-monotone dips at $h_{\mathrm{back}} \ge 2\text{--}3$ on $\mathrm{GELU}$, $\mathrm{SiLU}$, and $\mathrm{Mish}$), obeying the exact update and deterministic macro-step commutator identities:
\begin{align}
  \theta_{\mathrm{blk}}(e, j) &\;=\; \theta_{\mathrm{blk}}(e, j-1) - \eta_{\mathrm{blk}}^{\mathrm{ep}}\,w_{e,j}\,g_{\mathrm{blk},\mathcal{B}_{e,j}}(\theta_{e,j-1}), \label{eq:epoch-partition-update} \\
  \theta_{\mathrm{blk}}(e+1) - \theta_{\mathrm{blk}}(e) &\;=\; -\eta_{\mathrm{blk}}^{\mathrm{ep}}\,\bar{g}_{\mathrm{blk}}(\theta_e) + \mathcal{R}_{\mathrm{comm},\mathrm{blk}}(\theta_e). \label{eq:epoch-macro-step}
\end{align}
\paragraph{Unfreezing multi-layer feature learning via stencil separation and cone alignment.}
In an actual forward-and-backward pass, the macroscopic~\textup{(\textbf{M2})} stencil $h_{\mathrm{jet}}$ used to certify an activation's active window is an observer's yardstick, whereas backpropagation transports residuals along its own local secant $h_{\mathrm{back}} \in (0, h_{\mathrm{jet}}]$. Keeping those two scales distinct makes forward feature motion $J_{\mathrm{fwd}}$ and backward gradient transport $J_{\mathrm{back}}^*$ naturally adjoint-matched ($\varepsilon_{\mathrm{ally}} = 0$ identically whenever $J_{\mathrm{fwd}} = J_{\mathrm{back}}$, including active linear chambers of $\JMk{3}$ and shared-$h_{\mathrm{back}}$ secant or smooth slices), so first-order hidden updates aid loss descent ($\|J_{\mathrm{back}}^*\hat{R}\|_F^2 \ge 0$) from the outset. By contrast, coupling $h_{\mathrm{back}} = h_{\mathrm{jet}}$ introduces an $O(L_\sigma)$ stencil-mismatch term controlled via bounded-drift step ratios (as in Theorem~\ref{thm:ch10-autonomous-m2-cesgd}), whereas decoupling $(h_{\mathrm{jet}}, h_{\mathrm{back}})$ eliminates it identically ($\varepsilon_{\mathrm{ally}} = 0$); likewise, in simultaneous multiclass ($r_{\mathrm{task}} \ge 2$) updates, aligning the readout $W_{\mathrm{out}}$ with the lifted feature frame resolves the otherwise indefinite cross-term $M^\top G + G M$.

Once the network's natural geometry is respected, no Phase-II freeze ball $B_{H,2}$ is needed. On a bias-free $2$-layer network with $\sigma = \phi_+ \in \JMk{3}$, random $\pm 1$ signs deal active neurons on an antipodal pair $(+\mu, -\mu)$ into cross-silent opposing half-spaces ($G_+$ and $G_-$), each governed by Chapter~\ref{sec:hyperbolic-coupled-chapter}'s discrete Euler contraction $(1 - \eta^2\|u\|_2^2)$ at an exact $1 : 1$ learning rate ($\eta_1 = \eta_2 = \eta = \Theta(1)$) from $t = 0$ with zero phase switching. While Main Theorem~I\textup{(1)}'s trajectory arrival treats this two-layer $\phi_+$ cone, exact adjacent-layer Euler work conservation ($\langle W_1, g_{W_1}\rangle_F + \langle b_1, g_{b_1}\rangle = \langle W_2, g_{W_2}\rangle_F$) and mini-batch lock-step hold across arbitrary biased positively $1$-homogeneous affine layers, with readout zero-sum and bias DC-centering breaking the Cho--Saul common-mode collinearity wall (Appendix~\ref{app:proofs}). On general depth-$L$, $C$-class stacks, once a convex LSE readout-alignment bridge (Phase~Ib) places every cut $(V_\ell(E_1), C_\ell(E_1))$ inside Theorem~\ref{prop:ch10-bilateral-cones-horizon}'s bilateral Loewner cone, the doubly shear-invariant determinant $\mathcal{A}_\ell = \det(V_\ell^\top C_\ell)$ and Matrix AM--GM~\eqref{eq:matrix-amgm-floor} drive unfrozen convergence across any schedule retaining cone and Bregman step bounds. Conversely, when an activation is bounded ($|\sigma| \le B_\sigma$), driving logistic loss to $\varepsilon_{\mathrm{goal}}$ requires readout weight sum $\ge B_\sigma^{-1}\Lambda_{\mathrm{goal}}$ ($\Lambda_{\mathrm{goal}} = \log(\varepsilon_{\mathrm{goal}}^{-1} - 1)$), imposing the quadratic-model step ceiling $O\bigl(m^2(1 + \Lambda_{\mathrm{goal}})^{-2}\bigr)$ in Main Theorem~I\textup{(3)}.

For Main Theorem~I\textup{(1)}, given binary labels $y_s \in \{\pm 1\}$, signed logistic residual $r_s(t) := -y_s(1 + e^{y_s f_{\theta_t}(x_s)})^{-1}$, and mini-batch $\mathcal{B}_t \subseteq [N]$, set the active-gated batch vector
\begin{equation}\label{eq:ch15-active-gated-batch-vec}
  u_j(t) \;:=\; \frac{1}{|\mathcal{B}_t|}\sum_{\substack{s \in \mathcal{B}_t \\ \langle w_{1,j}(t),\, x_s\rangle > 0}} r_s(t)\,x_s.
\end{equation}
For~\textup{(2)}, write $\Lambda_{\log} := \frac{(L_{\mathrm{CE},1} - \pi_{\min})_+}{\pi_{\min}} + \log\frac{\min(L_{\mathrm{CE},1}, \pi_{\min})}{\varepsilon_{\mathrm{goal}}}$ ($L_{\mathrm{CE},1} := \log C + 1$). For~\textup{(3)}, define $\Lambda_{\mathrm{goal}} := \log(\varepsilon_{\mathrm{goal}}^{-1} - 1) \ge 1$ ($0 < \varepsilon_{\mathrm{goal}} \le (1 + e)^{-1} < \log 2$) on any bounded activation $\sigma : \mathbb{R} \to [-B_\sigma, B_\sigma]$ ($B_\sigma > 0$) with $\sigma(0) = 0$, $\bar{S}_{\mathrm{sym},\sigma,h_{\mathrm{back}}}(0) \ge s_0 > 0$, and $\sigma(\delta) \ge s_0\delta$ on $[0, r_0]$ ($s_0, r_0 > 0$).

\begin{theorem}[Main Theorem~I: Unfrozen Ratchet Closure, $1:1$ Co-Evolution, and the Sharp $(1 + \Lambda_{\mathrm{goal}})^{-2}$ Boundary]
\label{thm:ch15-unfrozen-euler-ratchet}
Under the setup above:
\leavevmode
\begin{enumerate}[label=\textup{(\arabic*)},leftmargin=2.2em,itemsep=2pt]
  \item \emph{Phase-free $1:1$ equal-rate co-evolution on $2$-layer positively homogeneous $\JMk{3}$ cones:}
  On $f_\theta(x) = \sum_{j=1}^m w_{2,j}\,\phi_+(\langle w_{1,j}, x\rangle)$ ($\phi_+(z) = \max(z, 0) \in \JMk{3}$) at exact $1:1$ rate $\eta_1 = \eta_2 = \eta > 0$, $\Delta w_{1,j}(t) = -\eta w_{2,j}(t)u_j(t)$ and $\Delta w_{2,j}(t) = -\eta\langle w_{1,j}(t), u_j(t)\rangle$ obey
  \begin{equation}\label{eq:ch15-relu-hyperbolic-contraction}
    \begin{aligned}
      w_{2,j}(t+1)^2 - \|w_{1,j}(t+1)\|_2^2
      &\;=\; \bigl(1 - \eta^2\|u_j(t)\|_2^2\bigr)\bigl(w_{2,j}(t)^2 - \|w_{1,j}(t)\|_2^2\bigr) \\
      &\qquad -\; \eta^2\Bigl(\|w_{1,j}(t)\|_2^2\|u_j(t)\|_2^2 - \langle w_{1,j}(t), u_j(t)\rangle^2\Bigr),
    \end{aligned}
  \end{equation}
  contracting parallel projections along any $u_{\mathrm{par}} = c\mu$ ($\|\mu\|_2 > 0$) by $(1 - \eta^2\|u_{\mathrm{par}}\|_2^2)$. On the balanced antipodal two-class pair $(x_+, x_-) = (+\mu, -\mu)$ ($y_\pm = \pm 1$) along any tie-free axis $\mu \in \mathbb{R}^d \setminus \{0\}$ ($\langle\varepsilon, \mu\rangle \neq 0$ for $\varepsilon \in \{\pm 1\}^d$), data-blind i.i.d.\ Rademacher initialization $w_{1,j}(0) \in \{\pm\sigma_0/\sqrt{d}\}^d$, $w_{2,j}(0) \in \{\pm\sigma_0\}$ ($\sigma_0 > 0$) populates both $G_+ := \{j : w_{2,j}(0) > 0, \langle w_{1,j}(0), \mu\rangle > 0\}$ and $G_- := \{j : w_{2,j}(0) < 0, \langle w_{1,j}(0), \mu\rangle < 0\}$ with probability $\ge 1 - 2(3/4)^m$. Conditioned on $G_+, G_- \neq \emptyset$, for every $0 < \eta \le 2\|\mu\|_2^{-1}$, $G_+$ and $G_-$ remain invariant and cross-silent, $f_{\theta_t}(\mu)$ and $-f_{\theta_t}(-\mu)$ move monotonically at every step, and some finite $T \in \mathbb{N}$ achieves $\mathcal{L}_{\mathrm{CE}}(\theta_t) \le \varepsilon_{\mathrm{goal}}$ for all $t \ge T$ ($\forall\varepsilon_{\mathrm{goal}} > 0$) with zero phase switching and zero freezing.
  \item \emph{Depth-$L$, $C$-class ($r_{\mathrm{task}} = C - 1 \ge 1$) unfrozen Phase-II Ratchet:}
  Suppose Phase~Ia ($0 \le e \le E_{1\mathrm{a}}$) opens $G_{L,\mathrm{coh}}(E_{1\mathrm{a}}) \succeq \mu_{\mathrm{act}} I_{r_{\mathrm{task}}}$ on $\Omega_{\mathrm{good}}$ and a Phase-Ib convex LSE readout-and-bias alignment bridge ($E_{1\mathrm{a}} \le e \le E_1$) places every cut $\ell \in [L]$ inside the bilateral Loewner cone ($G_\ell(E_1), D_\ell(E_1) \succ 0$, $\det G_\ell(E_1) \ge \delta_G > 0$, $\det D_\ell(E_1) \ge \delta_D > 0$, $\rho_{\mathrm{align}}(V_\ell(E_1), C_\ell(E_1)) \ge \rho_0 > 0$). Under decoupled-stencil alignment $\|(J_{\mathrm{fwd}} - J_{\mathrm{back}})v\|_2 \le \varepsilon_{\mathrm{ally}}\|v\|_2$ and $\|J_{\mathrm{back}}^\top R\|_2 \ge \sigma_{\min,R}\|R\|_2$ ($0 \le \varepsilon_{\mathrm{ally}} < \sigma_{\min,R}$, with $\varepsilon_{\mathrm{ally}} = 0$ whenever $J_{\mathrm{fwd}} = J_{\mathrm{back}}$), step-wise bilateral cone retention ($\kappa_{G,\ell}, \kappa_{D,\ell} \ge 0$, $\rho_{\mathrm{align}}(V_\ell(e), C_\ell(e)) \ge \rho_0$), outlier domination $\|F_\ell^{(S)}(e)u\|_2 \le \theta_{\mathrm{out}}\|F_\ell(e)u\|_2$ ($\theta_{\mathrm{out}} \in [0, 1)$), and active-step Bregman descent regularity (Theorem~\ref{thm:ch10-bregman-margin-loss}\textup{(1)}) across $E_1 \le e < \tau_{\mathrm{ep}}$, Supporting Lemma~\ref{thm:ch10-two-phase-stein-closure}\textup{(2)}, $\mathrm{SL}_{r_{\mathrm{task}}}$-invariant $\mathcal{A}_\ell = \det(V_\ell^\top C_\ell)$, and polynomial Matrix AM--GM (Lemma~\ref{lem:app-rational-schur-calculus}\textup{(1)}) enforce
  \[
    \bigl(\det F_\ell^{\mathrm{bulk}}(e)\bigr)^2 \;\ge\; (1 - \theta_{\mathrm{out}})^{2r_{\mathrm{task}}}\rho_0\,\delta_G\delta_D\,\bigl[(1 + \kappa_{G,\ell})(1 + \kappa_{D,\ell})\bigr]^{r_{\mathrm{task}}(e - E_1)}
  \]
  with zero $B_{H,2}$ freeze ball and reach $\mathcal{L}_{\mathrm{CE}}(\theta_e) \le \varepsilon_{\mathrm{goal}}$ for some $e \le \tau_{\mathrm{ep}}$.
  \item \emph{Sharp discrete-curvature necessity of $(1 + \Lambda_{\mathrm{goal}})^{-2}$ on bounded activations:}
  On $f_\theta(x) = \sum_{j=1}^m w_{2,j}\sigma(\langle w_{1,j}, x\rangle)$ ($m \ge 1$, $|\sigma| \le B_\sigma$), attaining $\log(1 + e^{-f_\theta(x_*)}) \le \varepsilon_{\mathrm{goal}} \le (1 + e)^{-1}$ forces $\|w_2\|_1 \ge B_\sigma^{-1}\Lambda_{\mathrm{goal}}$ and $\max_{j \in [m]}|w_{2,j}| \ge W_{\min} := \Lambda_{\mathrm{goal}}/(m B_\sigma)$. Under the global quadratic Bregman upper model $\log(1 + e^{-u}) \le \log 2 - \frac{1}{2}u + \frac{1}{8}u^2$, at any boundary input $x$ ($\|x\|_2 > 0$) with baseline $f_\theta(x) = 0$ (residual $q = \frac{1}{2}$) and $z_j = 0$ on a positive dominant unit $w_{2,j} \ge W_{\min}$ (or $|w_{2,j}| \ge W_{\min}$ under odd symmetry $\sigma(-\delta) \le -s_0\delta$) with nominal jump $\Delta z := \frac{1}{2}\eta_1 s_0 |w_{2,j}|\|x\|_2^2 \in (0, r_0]$, one-step upper-model descent requires $\eta_1 \le \frac{8}{s_0^2 w_{2,j}^2 \|x\|_2^2} \le \frac{8}{s_0^2 W_{\min}^2 \|x\|_2^2} \le \frac{32\,m^2 B_\sigma^2}{s_0^2 \|x\|_2^2 (1 + \Lambda_{\mathrm{goal}})^2} = O\bigl(m^2\Lambda_{\mathrm{goal}}^{-2}\bigr)$ (tightening to $O(\Lambda_{\mathrm{goal}}^{-2})$ when a single unit carries $|w_{2,j}| = \Theta(\Lambda_{\mathrm{goal}}/B_\sigma)$, while $\eta_1 s_0^2 w_{2,j}^2 \|x\|_2^2 > 8$ causes actual opposing-label pair loss $\frac{1}{2}[\log(1 + e^{-f'}) + \log(1 + e^{f'})]$ at $(x, \pm 1)$ to overshoot its Bayes floor $\log 2$).
\end{enumerate}
\end{theorem}

\begin{remark}[The $r_{\mathrm{task}} = 1$ vs.\ $r_{\mathrm{task}} \ge 2$ Non-Commutative Quenching Boundary]
\label{rem:ch15-noncomm-multiclass-boundary}
Why does Main Theorem~I\textup{(1)} ($r_{\mathrm{task}} = 1$) discharge from $t = 0$ with zero cone premise, whereas Main Theorem~I\textup{(2)} ($r_{\mathrm{task}} \ge 2$) conditions on bilateral cone retention? Consider anisotropic per-class margin quenching in matrix coordinates,
\[
  U_{t+1} \;=\; U_t(I_r + \eta S_t),
  \qquad
  W_{t+1} \;=\; W_t(I_r - \eta S_t),
\]
with symmetric positive semidefinite rates $S_t \succeq 0$ and $\eta > 0$. Setting the ordered right-normalizer $R_t := \prod_{\tau=0}^{t-1}(I_r + \eta S_\tau)$ ($R_{t+1} = R_t(I_r + \eta S_t)$, $R_0 = I_r$) and Cayley contraction $K_t := (I_r - \eta S_t)(I_r + \eta S_t)^{-1}$, the normalized difference mode $\widehat{W}_t := W_t R_t^{-1}$ evolves by
\[
  \widehat{W}_{t+1} \;=\; \widehat{W}_t\bigl(R_t K_t R_t^{-1}\bigr).
\]
At $r = 1$, scalars commute identically, so $R_t K_t R_t^{-1} = K_t = (1 - \eta s_t)/(1 + \eta s_t) \in (0, 1)$ whenever $0 < \eta s_t < 1$, contracting $|\widehat{W}_t|$ unconditionally at every step. At $r \ge 2$, non-commuting $S_\tau$ break this similarity cancellation: taking $S_0 = \mathrm{diag}((L - 1)/\eta, 0) \succeq 0$ ($L > 2$) and $S_1 = \frac{1}{2\eta}\bigl(\begin{smallmatrix}1 & -1 \\ -1 & 1\end{smallmatrix}\bigr) \succeq 0$ gives $R_1 = \mathrm{diag}(L, 1)$ and $K_1 = \frac{1}{2}\bigl(\begin{smallmatrix}1 & 1 \\ 1 & 1\end{smallmatrix}\bigr)$, whose conjugate $R_1 K_1 R_1^{-1} = \frac{1}{2}\bigl(\begin{smallmatrix}1 & L \\ L^{-1} & 1\end{smallmatrix}\bigr)$ satisfies $\|(R_1 K_1 R_1^{-1})e_2\|_2 = \frac{1}{2}\sqrt{L^2 + 1} > L/2 \gg 1$ (and $\|e_1^\top(R_1 K_1 R_1^{-1})\|_2 > L/2$) in a single step despite $0 \preceq K_1 \preceq I_2$ (proved polymorphically over arbitrary linear ordered fields in Proposition~\ref{prop:part5-r1-vs-r2-noncomm-boundary}, Chapter~\ref{sec:part5-scale-native-positioning}).
\end{remark}

\paragraph{Folding $2^P$ zero-centroid valleys through the second jet at the kink.}
Main Theorem~I\textup{(2)} and Theorem~\ref{thm:ch10-autonomous-m2-cesgd} establish multi-layer nonlinear feature extraction and outlier silencing on tasks with non-degenerate valley contrast ($\sigma_{\min}(X_{\mathrm{val}}) > 0$). In the complementary zero-centroid regime ($X_{\mathrm{val}}(\pi) = 0$)---including XOR, concentric shells, or a positive class distributed across $2^P$ antipodal corners of a $P$-dimensional hypercube around a central negative class---all affine predictors stay floored at logistic loss $\ge \log 2$, and any local cover or memorized bump construction that visits pockets one by one costs $\Omega(2^P)$ samples.

A Jet Mother Wavelet $\sigma \in \JMk{k}$ resolves all $2^P$ pockets together without visiting them individually because its discrete second jet rectifies variance into mean separation (Proposition~\ref{prop:ch15-phase-zero-birth}). Around an active curvature anchor $z_2$ (such as $z_2 = 0$ on asymmetric $\JMk{3}$ ramps $\phi_+, \mathrm{SiLU}, \mathrm{GELU}, \mathrm{Mish}$, or an off-inflection convex anchor $z_2 < 0$ on odd $\JMk{2}$ sigmoids such as $\tanh$), write $\xi(w) := \bar{S}_{\mathrm{sym},\sigma,h}(z_2 + w) - \bar{S}_{\mathrm{sym},\sigma,h}(z_2) - c_2 w$. Across noisy transverse shifts $v$ and signal projections $u$, the width-$2h$ symmetric secant satisfies the two-point finite-window increment envelope
\begin{equation}\label{eq:ch15-relu-secant-identity}
  \begin{aligned}
    \bigl|\xi(v + u) - \xi(v)\bigr|
    &\;\le\; M_2\bigl(2|v| + |u|\bigr)|u| \quad (|v| + |u| \le r_{\mathrm{win}} \le h), \\
    c_2 \;>\; 0, \qquad M_2 &\;\ge\; 0, \qquad M_2\,r_{\mathrm{win}} \;\le\; \tfrac{1}{4}c_2,
  \end{aligned}
\end{equation}
subsuming $|\xi(u)| \le M_2 u^2$ at $v = 0$, reducing at $M_2 = 0, r_{\mathrm{win}} = h$ to exact affine linearity $c_2 = \frac{1}{2h} = \Delta_h^{(2)}\phi_+(-h)/(2h^2)$ on $\phi_+$ at $z_2 = 0$, and holding with explicit $c_2 > 0, M_2 < \infty$ on curved $\JMk{k}$ wavelets (e.g.\ $\mathrm{SiLU}$ at $z_2 = 0, h = 1, r_{\mathrm{win}} = \frac{1}{32}$ with $c_2 = \frac{e^2 + 2e - 1}{2(e + 1)^2} > \frac{3}{8}$, $c_{\mathrm{even}} = \frac{2}{9}$, $M_2 = \frac{5}{2}$, giving $2M_2 r_{\mathrm{win}} = \frac{5}{32} < \frac{1}{2}c_2$).
Multiplying zero-centroid inputs $x$ by $\bar{S}_{\mathrm{sym},\sigma,h}(z_2 + \langle w_{1,j}, x\rangle)$ turns the Layer-$1$ population (or class-centered fresh-batch) signal-subspace gradient directly into a perturbed matrix power iteration driven by the second-moment contrast $\Delta\Sigma_U \succ 0$: hypercube Bessel orthogonality cancels $\sqrt{P}$ from the $M_2 u^2$ remainder, so units with $w_{2,j} = +c_{\mathrm{out}}$ amplify their projection onto the $P$-dimensional signal subspace $U$ at rate $\ge (1 + \frac{1}{2}\gamma)^t$ (exact $(1 + \gamma)^t$ at $M_2 = 0$) while units with $w_{2,j} = -c_{\mathrm{out}}$ contract at rate $\le (1 - \frac{1}{2}\gamma)^t$ across $T_{\mathrm{amp}} = O\bigl(\gamma^{-1}(\log(d/P) + 1)\bigr)$ steps. Because a data-blind Rademacher draw places $\sigma_1^2 P/d$ expected energy in $U$ (and exact deterministic energy $\sigma_1^2 P/d$ on coordinate-aligned signal subspaces)---matching the $1/d$ scale of step-$0$ empirical noise fluctuations on $U$---ambient dimension $d$ cancels identically at $t = 0$, certifying initial empirical SNR dominance in $N = O\bigl(P(1 + \rho^2/R_U^2)\bigr)$ samples (and $N_{\mathrm{tot}} = T_{\mathrm{amp}} N_{\mathrm{step}}$ total samples across fresh per-step empirical batches). Pairing the amplified $+c_{\mathrm{out}}$ and contracted $-c_{\mathrm{out}}$ groups reinforces with even second-difference curvature $c_{\mathrm{even}}^2 > 0$ to fold all $2^P$ pockets simultaneously onto a single separated feature fiber; and when a task pairs a first-order coarse stage $U_C$ with an orthogonal zero-centroid $2^P$-pocket fine stage $U_F$, Chapter~\ref{sec:hyperbolic-coupled-chapter}'s exponential Bregman self-quenching $(C - 1)e^{-\gamma_C}$ quiets Era-$1$ coarse backflow once $\gamma_C$ opens so Era-$2$'s second-jet folding runs cleanly.

\begin{theorem}[Main Theorem~II: Autonomous $2^P \to C$ Multimodal Folding from Data-Blind Initialization]
\label{thm:ch15-multimodal-power-folding}
Decompose $\mathbb{R}^d = U \oplus U^\perp$ ($1 \le P := \dim U \le d$, orthonormal basis $U_0 \in \mathbb{R}^{d \times P}$, $P_U := U_0 U_0^\top$, $x = x_U + x_\perp$). Under balanced binary classes ($\pi_+ = \pi_- = \frac{1}{2}$), let class $+1$ be uniform over $\mathcal{V}_+ := \{U_0\varepsilon r_0 : \varepsilon \in \{\pm 1\}^P\}$ ($r_0 > 0$, $R_U^2 := P r_0^2$), let class $-1$ have $x_U = 0$, and let $x_\perp \in U^\perp$ be zero-mean transverse noise with $\|x_\perp\|_2 \le \rho$, class-$+1$ transverse independence $x_\perp \perp\!\!\!\perp x_U$ (product ensemble over $(\varepsilon, x_\perp)$), and matched class-$\pm 1$ transverse law:
\leavevmode
\begin{enumerate}[label=\textup{(\arabic*)},leftmargin=2.2em,itemsep=2pt]
  \item \emph{First-order blindness vs.\ second-moment contrast:} $X_{\mathrm{val}}(\pi) = 0$ and $\mathcal{L}_{\mathrm{CE}}(f_{\mathrm{aff}}) \ge \log 2$ for every affine $f_{\mathrm{aff}}(x) = \langle w, x\rangle + b$, whereas $\Delta\Sigma = (R_U^2/P) P_U = r_0^2 P_U$ ($\Delta\Sigma_U = r_0^2 P_U \succ 0$ on $U$).
  \item \emph{Layer-$1$ curved-secant power amplification and $(d, 2^P)$-free $\JMk{k}$ folding:} Fix $b_{1,j} = z_2$, readout $w_{2,j} \in \{\pm c_{\mathrm{out}}\}$, and $0 < r_{\mathrm{win}} \le h$ obeying~\eqref{eq:ch15-relu-secant-identity} ($c_2 > 0$, $0 \le 2 M_2 r_{\mathrm{win}} \le \frac{1}{2}c_2$) and even second-difference floor $\frac{1}{2}(\sigma(z_2 + u_2) + \sigma(z_2 - u_2)) - \frac{1}{2}(\sigma(z_2 + u_1) + \sigma(z_2 - u_1)) \ge \frac{1}{2}c_{\mathrm{even}}(u_2^2 - u_1^2)$ ($0 \le u_1 \le u_2 \le r_{\mathrm{win}}$, $c_{\mathrm{even}} > 0$; witnessed both at $M_2 = 0, c_{\mathrm{even}} = c_2 = \frac{1}{2h}$ by $\phi_+ \in \JMk{3}$ at $z_2 = 0$ and at $M_2 > 0$ by smooth curved $\JMk{3}^{\mathrm{qm}}$ ramps such as $\mathrm{SiLU}$ at $z_2 = 0$ and convex off-inflection $\JMk{2}$ anchors $z_2 < 0$). From data-blind Rademacher draws $w_{1,j}(0) \in \{\pm\sigma_1/\sqrt{d}\}^d$ at the coordinate-aligned (or expectation-level) baseline energy $\|U_0^\top w_{1,j}(0)\|_2^2 = \sigma_1^2 P/d$ (holding deterministically for every Rademacher draw when $U_0$ is coordinate-aligned, and in expectation $\mathbb{E}[\|U_0^\top w_{1,j}(0)\|_2^2] = \sigma_1^2 P/d$ for general rotated $U_0$, treated below in~\textup{(b)}) with initial transverse cap $\max_k |\langle w_{1,j}(0), x_{\perp,k}\rangle| \le r_{\perp,0}$, noisy active-window budget $2\sigma_1 R_U + r_{\perp,0} + \frac{3}{2}(\rho^2/r_0)\sigma_1 \le r_{\mathrm{win}}$ (reducing to $2\sigma_1 R_U \le r_{\mathrm{win}}$ when $\rho = 0$), and $0 < \gamma := \frac{1}{4}\eta c_{\mathrm{out}} c_2 r_0^2 \le \frac{1}{3}$ (allowing $\gamma < 1$ when $M_2 = 0$):
  \begin{enumerate}[label=\textup{(\alph*)},leftmargin=1.8em,itemsep=1pt,topsep=2pt]
    \item Iterating the full noisy $q_0 = \frac{1}{2}$ class-balanced Layer-$1$ symmetric-secant update over $(\varepsilon, x_\perp)$ simultaneously sandwiches $(1 + \frac{1}{2}\gamma)^t\|U_0^\top w_{1,j}(0)\|_2 \le \|U_0^\top w_{1,j}(t)\|_2 \le (1 + \frac{3}{2}\gamma)^t\|U_0^\top w_{1,j}(0)\|_2$ on $w_{2,j} = +c_{\mathrm{out}}$ and $(1 - \frac{3}{2}\gamma)^t\|U_0^\top w_{1,j}(0)\|_2 \le \|U_0^\top w_{1,j}(t)\|_2 \le (1 - \frac{1}{2}\gamma)^t\|U_0^\top w_{1,j}(0)\|_2$ on $w_{2,j} = -c_{\mathrm{out}}$ (reducing at $M_2 = 0$ to exact $U_0^\top w_{1,j}(t) = (1 \pm \gamma)^t U_0^\top w_{1,j}(0)$ within $T_{\mathrm{amp}} \le \gamma^{-1}\log(d/P) + 1$), caps cumulative transverse drift automatically by $|\langle w_{1,j}(t), x_{\perp,k}\rangle| \le r_{\perp,0} + \frac{3}{2}(\rho^2/r_0)\sigma_1$ via reverse-geometric telescoping $\sum_{s < t}\|U_0^\top w_{1,j}(s)\|_2 \le (3/\gamma)\sigma_1$ (with zero auxiliary regularization), and reaches first-hitting $\sigma_1 \le \|U_0^\top w_{1,j}(T_{\mathrm{amp}})\|_2 \le 2\sigma_1$ within $1 \le T_{\mathrm{amp}} \le 2\gamma^{-1}\log(d/P) + 1$ steps while keeping $|\langle w_{1,j}(t), v_\varepsilon\rangle| + |\langle w_{1,j}(t), x_{\perp,k}\rangle| \le r_{\mathrm{win}}$ for all $0 \le t \le T_{\mathrm{amp}}$.
    \item At $t = 0$, accounting for both signal-internal pocket variance and transverse cross-noise cancels $\sigma_1^2/d$ identically on $U$, so $N \ge 4 C_{\mathrm{var}} P(1 + \rho^2/R_U^2) = O\bigl(P(1 + \rho^2/R_U^2)\bigr)$ samples certify step-$0$ empirical signal dominance free of $d$ and $2^P$. Across $T_{\mathrm{amp}}$ fresh per-step class-centered empirical batches under the window budget $2\sigma_1 R_U + r_{\perp,0} + \frac{3}{2}(\rho^2/r_0)\sigma_1 \le r_{\mathrm{win}}$, total streaming sample complexity is $N_{\mathrm{tot}} = T_{\mathrm{amp}} N_{\mathrm{step}} = O\bigl(P(1 + \rho^2/R_U^2)\gamma^{-1}(\log(d/P) + 1)\bigr)$, remaining strictly $2^P$-free and logarithmic in $d$. Moreover, for an arbitrary rotated orthonormal frame $U_0$, Paley--Zygmund anti-concentration gives $\mathbb{P}\bigl[\|U_0^\top w_{1,j}(0)\|_2^2 \ge \frac{1}{4}\sigma_1^2 P/d\bigr] \ge \frac{9}{16(1 + 2/P)}$ ($\ge \frac{9}{32}$ for $P \ge 2$, and $\ge \frac{3}{16}$ for $P = 1$), so across $m$ i.i.d.\ Rademacher units at least one active unit meets this floor with probability at least $1 - (23/32)^m$ for $P \ge 2$ (and $1 - (13/16)^m$ for $P = 1$), attaining $\|U_0^\top w_{1,j}(T_{\mathrm{amp}})\|_2 \ge \sigma_1$ within $T_{\mathrm{amp}} \le 2\gamma^{-1}\log(4d/P) + 1$ steps.
    \item Evaluating the canonical $4P$-unit axis-paired representation at the achieved amplified and contracted scales ($\alpha_{\mathrm{pos}} := \|U_0^\top w_+(T_{\mathrm{amp}})\|_2/\sqrt{P}$, $\alpha_{\mathrm{neg}} := \|U_0^\top w_-(T_{\mathrm{amp}})\|_2/\sqrt{P}$) maps all $2^P$ pockets onto one separated representation with uniform gap $\mu_{\mathrm{fold}} = c_{\mathrm{out}} c_{\mathrm{even}}(\alpha_{\mathrm{pos}}^2 - \alpha_{\mathrm{neg}}^2)R_U^2 > 0$, exact pocket uniformity $f_{\mathrm{fold}}(v_{\varepsilon_1}) = f_{\mathrm{fold}}(v_{\varepsilon_2})$, rank-$1$ Gram floor $\hat{H}_{1,\mathrm{val}}(T_{\mathrm{amp}})^\top\hat{H}_{1,\mathrm{val}}(T_{\mathrm{amp}}) \succeq c_{\mathrm{fold}} I_1$ ($c_{\mathrm{fold}} > 0$), and $c_{\mathrm{even}}^2 r_0^4 > 0$ readout reinforcement.
  \end{enumerate}
  \item \emph{Coarse-to-fine self-quenching cascade:} Across orthogonal shells $U_C \perp U_F$ ($\sigma_{\min}(X_{\mathrm{val},C}) > 0$ on $C \ge 2$ macro-classes; $X_{\mathrm{val},F} = 0$, $\Delta\Sigma_{U,F} = r_{0,F}^2 P_{U_F} \succ 0$) with backward gain $B_{\mathrm{back}} > 0$ and fine drive floor $q_{F,\min} > 0$, once Era-$1$ coarse margin reaches $\gamma_C \ge \log\bigl(4(C - 1)\max(1, B_{\mathrm{back}})/q_{F,\min}\bigr)$, Bregman quenching ($1 - p_{y,C} \le (C - 1)e^{-\gamma_C}$) bounds coarse residual and backflow by at most $\frac{1}{4}q_{F,\min}$, leaving net fine residual $\ge \frac{3}{4}q_{F,\min}$ so Era-$2$ $2^P \to C$ folding hands off directly to Main Theorem~I\textup{(2)}.
\end{enumerate}
\end{theorem}

\begin{table}[ht]
\centering\small\setlength{\tabcolsep}{4.5pt}\renewcommand{\arraystretch}{1.28}
\caption{Synthesis of the Chapter~\ref{sec:antilazy-ratchet-metric} space--time closure hierarchy across valley geometry, stencil coupling, and Phase-II rate scaling.}\label{tab:ch15-main-theorems-synthesis}
\begin{tabular}{@{}>{\raggedright\arraybackslash}p{0.21\textwidth}>{\raggedright\arraybackslash}p{0.21\textwidth}>{\raggedright\arraybackslash}p{0.22\textwidth}>{\raggedright\arraybackslash}p{0.27\textwidth}@{}}
\toprule
Closure Theorem & Valley \& Activation Scope & Phase-II Carrier \& Stencil & Step Ratio $\tilde{\eta}_{\mathrm{hid}}^{\mathrm{ep}}/\eta_{\mathrm{out}}^{\mathrm{ep}}$ \& Complexity \\
\midrule
\textbf{Autonomous Multi-Layer Closure} (Thm.~\ref{thm:ch10-autonomous-m2-cesgd}) & $\sigma_{\min}(X_{\mathrm{val}}) > 0$; biased depth-$L$ $\JMk{k_*}^{\mathrm{qm}}(\varepsilon_{\mathrm{dip}})$ & Single stencil $h$; norm-ball Phase~II ($t = 0 \to \tau_{\mathrm{ep}}$, no Phase~Ib) & $O\bigl((1 + \Lambda_{\log})^{-2}\bigr)$ in Phase~IIb; $m \ge m_*$ \\
\textbf{Main Theorem~I} (Thm.~\ref{thm:ch15-unfrozen-euler-ratchet}) & Positively homog.\ $\JMk{3}$ \& $C \ge 2$ depth-$L$ $\JMk{k}$ & Unfrozen bilateral cone; $(h_{\mathrm{jet}}, h_{\mathrm{back}})$ + Phase~Ib & Exact $1:1$ on homog.\ $\JMk{3}$; $O\bigl((1 + \Lambda_{\mathrm{goal}})^{-2}\bigr)$ bounded ceiling \\
\textbf{Main Theorem~II} (Thm.~\ref{thm:ch15-multimodal-power-folding}) & $X_{\mathrm{val}} = 0$, $2^P$ pockets \& $U_C \perp U_F$; general $\JMk{k}$ & $2$-jet secant power iteration + Bregman quench & $T_{\mathrm{amp}} = O\bigl(\gamma^{-1}(\log(d/P) + 1)\bigr)$; step-$0$ $N = O\bigl(P(1 + \rho^2/R_U^2)\bigr)$ \\
\bottomrule
\end{tabular}
\end{table}

\paragraph{Autonomous multi-layer curved-wavelet closure from data-blind initialization.}
Alongside Main Theorems~I and~II, Theorem~\ref{thm:ch10-autonomous-m2-cesgd} supplies an end-to-end deterministic trajectory closure directly from data-blind initialization $t = 0$ across general $(N, C)$ datasets, biased stacks of depth $2 \le L \le L_{\max}$, arbitrary epoch partitions $K \ge 2$, and curved or non-monotone activations $\sigma \in \JMk{k_*}^{\mathrm{qm}}(\varepsilon_{\mathrm{dip}})$ ($\tanh$, $\mathrm{ReLU}$, $\mathrm{SiLU}$, $\mathrm{GELU}$, and $\mathrm{Mish}$), with zero Phase-Ib premise, zero Gr\"onwall exponentials, and zero Leave-One-Out shadow networks (Definition~\ref{def:ch15-balanced-ratchet-regime}, Lemma~\ref{lem:ch15-three-way-split-budget}, Proposition~\ref{prop:ch15-non-vacuity-witness}, and Remark~\ref{rem:ch15-minibatch-cesgd-corollary} in Appendix~\ref{app:proofs}; Figure~\ref{fig:two-phase-spacetime-ratchet}). Because Phase~II encloses hidden-layer drift inside an isotropic Euclidean norm ball $B_{\mathrm{hid},2}^{\mathrm{II}}$ at a single stencil $h_{\mathrm{back}} = h_{\mathrm{jet}} = h$, its resulting worst-case step-size envelope (quantified in Appendix~\ref{app:proofs}, Table~\ref{tab:ch15-constant-dictionary}) directly motivates Main Theorem~I\textup{(2)}'s decoupled $(h_{\mathrm{jet}}, h_{\mathrm{back}})$ bilateral-cone geometry. Stage-$1$ forward contrast propagation in Theorem~\ref{thm:ch10-autonomous-m2-cesgd} uses the active-window forward-chord floor~\eqref{eq:local-forward-slope-floor} ($\delta_{\mathrm{sep},\ell} = \varepsilon_{\mathrm{osc},\ell} = 0$ on smooth windows and shifted $\phi_+$, whereas $z_2 = 0$ kink crossing is handled by Proposition~\ref{prop:ch15-phase-zero-birth} and Main Theorem~II) and tangentiality~\eqref{eq:m1-coherent-shear-compat}:

\begin{theorem}[Autonomous Multi-Layer Curved-Wavelet Epoch-Partition Closure]\label{thm:ch10-autonomous-m2-cesgd}
Under empirical data hypotheses $\frac{1}{N}\sum_{s=1}^N\|x_s\|_2^2 \le R_X^2$, $\sigma_{\min}(X_{\mathrm{val}}) > 0$, $\pi_{\min}, \lambda_{\mathrm{tr}} > 0$, dispersion caps $\mathcal{E}_{\mu,W}(x)/\lambda_{\mathrm{tr}} \le \varepsilon_{\mathrm{disp}}^{\mathrm{I}}$ and~\eqref{eq:v-feat-ii-cap}, tangentiality~\eqref{eq:m1-coherent-shear-compat}, and active-window forward-slope floor~\eqref{eq:local-forward-slope-floor} in Definition~\ref{def:ch15-balanced-ratchet-regime} ($m_\ell \ge m_*(k, r_{\mathrm{task}}, \delta_{\mathrm{init}})$, $\sigma \in \JMk{k_*}^{\mathrm{qm}}(\varepsilon_{\mathrm{dip}})$), conditioned on $\theta_0(\omega) \in \Omega_{\mathrm{good}}$ ($\mathbb{P}[\Omega_{\mathrm{good}}] \ge 1 - \delta_{\mathrm{init}}$), simultaneous width-$2h$ symmetric-secant epoch-partition CE-SGD~\eqref{eq:epoch-partition-update} satisfies deterministically across every partition sequence:
\textup{(1)}~across Phase~I ($0 \le e \le E_1$), $|S_\ell^{\mathrm{neu}}(e)| < \rho_{\mathrm{out}} m_\ell$ and $G_{L,\mathrm{coh}}(E_1) \succeq \mu_{\mathrm{act}} I_{r_{\mathrm{task}}}$ ($\mu_{\mathrm{act}} \ge \frac{1}{4}s_{h,L}(E_{1,1})^2 > 0$, $\sigma_{\min}(Q_\ell^\top U_{\mathrm{coh},\ell}(E_1)) \ge \frac{5}{4}C_{\mathrm{ig},\ell}$);
\textup{(2)}~across Phase~II ($E_1 \le e < \tau_{\mathrm{ep}} \le E_1 + E_2$), $G_{L,\mathrm{coh}}(e) \succeq \frac{9}{16}\mu_{\mathrm{act}} I_{r_{\mathrm{task}}}$ and $\mathcal{L}_{\mathrm{CE}}(\theta_e) - \mathcal{L}_{\mathrm{CE}}(\theta_{e+1}) \ge c_{\mathrm{desc}}c_{\mathrm{drop}}^{\mathrm{aug}}\eta_{\mathrm{out}}^{\mathrm{ep}}\min(\pi_{\min}, \mathcal{L}_{\mathrm{CE}}(\theta_e))^2$, reaching $\mathcal{L}_{\mathrm{CE}}(\theta_{\tau_{\mathrm{ep}}}) \le \varepsilon_{\mathrm{goal}}$; and
\textup{(3)}~at $\tau_{\mathrm{ep}}$, valley margins satisfy $\gamma_{\mathrm{margin}}(\bar{f}_c(\tau_{\mathrm{ep}}), c) \ge \gamma_{\mathrm{tr}} := \log(\pi_{\min}/(2\varepsilon_{\mathrm{goal}}))$ with strictly non-zero hidden displacement $\|A_1(\tau_{\mathrm{ep}}) - A_1(0)\|_F/\sqrt{m_1} \ge C_{\mathrm{ig},1} - B_{\mathrm{hid},2}^{\mathrm{II}} \ge \frac{1}{2}c_{\mathrm{macro}}\sqrt{\pi_{\min}}\,h/R_X > 0$.
\end{theorem}

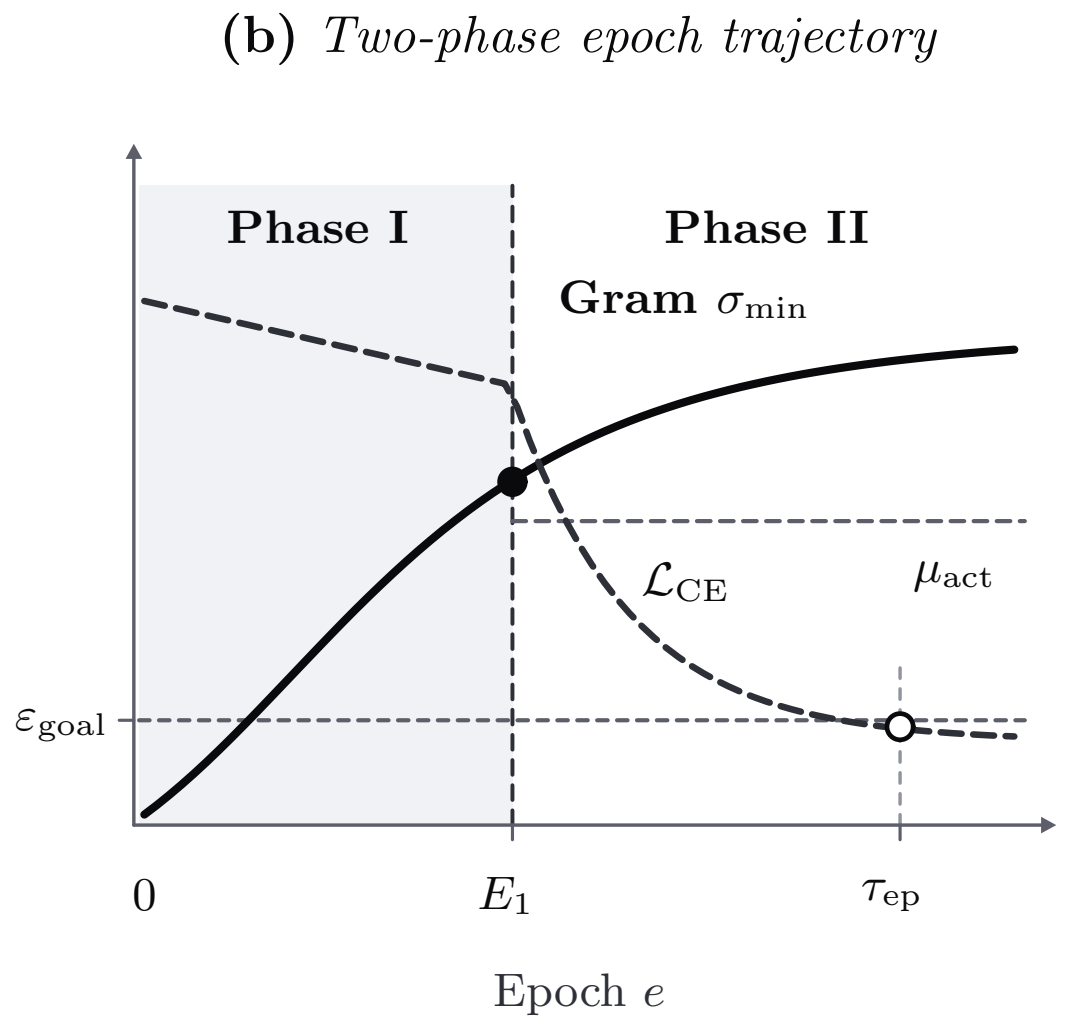
\begin{figure}[ht]
\centering
\resizebox{0.98\textwidth}{!}{\input{figures/fig23_two_phase_spacetime_ratchet.tex}}
\caption{Space--time closure under~\textup{(\textbf{M1})+(\textbf{M2})} epoch-partition CE-SGD: \textbf{(a)}~the active bulk window $[z_2 - r_{\mathrm{act}}, z_2 + r_{\mathrm{act}}]$ maintains $\bar{S}_{\mathrm{sym}} \ge \bar{s}_{\mathrm{anchor}} > 0$ while sparse outliers ($|S_\ell^{\mathrm{neu}}| < \rho_{\mathrm{out}} m_\ell$) are silenced; \textbf{(b)}~Phase~I ($0 \to E_1$) opens the feature Gram floor above $\mu_{\mathrm{act}}$ and Phase~II drives $\mathcal{L}_{\mathrm{CE}}$ below $\varepsilon_{\mathrm{goal}}$ by $\tau_{\mathrm{ep}}$.}
\label{fig:two-phase-spacetime-ratchet}
\end{figure}

%% file: figures/fig23_two_phase_spacetime_ratchet.tex
\begingroup
\linespread{1.0}\selectfont\normalfont\normalsize
\setlength{\unitlength}{1pt}%
\setlength{\parindent}{0pt}%
\definecolor{ink}{rgb}{0.04,0.04,0.05}%
\definecolor{slate}{rgb}{0.18,0.19,0.22}%
\definecolor{muted}{rgb}{0.24,0.25,0.28}%
\providecommand{\partsc}[1]{}\renewcommand{\partsc}[1]{{\small\color{slate}P{\scriptsize\kern0.05em A\kern0.05em R\kern0.05em T}~#1}}%
\providecommand{\partch}[1]{}\renewcommand{\partch}[1]{{\scalebox{0.90}{\small\itshape\color{slate} #1}}}%
\providecommand{\partnm}[1]{}\renewcommand{\partnm}[1]{{\small\bfseries\color{ink} #1}}%
\providecommand{\ptitle}[2]{}\renewcommand{\ptitle}[2]{{\small\textbf{(#1)}\ \textit{#2}}}%
\providecommand{\flbl}[1]{}\renewcommand{\flbl}[1]{{\small #1}}%
\providecommand{\fbf}[1]{}\renewcommand{\fbf}[1]{{\small\bfseries #1}}%
\providecommand{\fit}[1]{}\renewcommand{\fit}[1]{{\scalebox{0.90}{\small\itshape\color{slate} #1}}}%
\providecommand{\axlbl}[1]{}\renewcommand{\axlbl}[1]{{\footnotesize\color{slate} #1}}%
\providecommand{\fsm}[1]{}\renewcommand{\fsm}[1]{{\footnotesize #1}}%
\providecommand{\fsmbf}[1]{}\renewcommand{\fsmbf}[1]{{\footnotesize\bfseries #1}}%
\vbox to 216.00bp{\hbox to 456.00bp{\color{ink}%
  \begin{picture}(456.00,216.00)(0,0)%
    \put(0,0){\includegraphics[width=456.00bp,height=216.00bp]{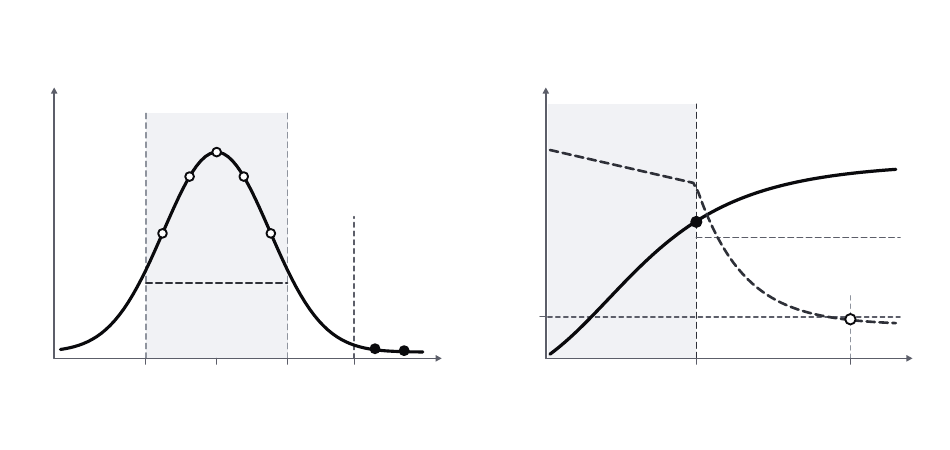}}%
    \put(10.00,192.00){\parbox{214.00bp}{\centering \ptitle{a}{Active bulk vs.\ outlier silencing}}}
    \put(70.00,149.00){\parbox{68.00bp}{\centering \fsmbf{active bulk}}}
    \put(23.00,102.00){\parbox{42.00bp}{\raggedleft \fsmbf{$\bar{S}_{\mathrm{sym}}$}}}
    \put(78.00,67.00){\parbox{52.00bp}{\centering \fsm{$\bar{s}_{\mathrm{anchor}}$}}}
    \put(131.00,122.00){\parbox{82.00bp}{\centering \fsm{$|S_\ell^{\mathrm{neu}}|<\rho_{\mathrm{out}}m_\ell$}}}
    \put(165.00,62.00){\parbox{44.00bp}{\centering \fsm{outliers}}}
    \put(42.00,28.00){\parbox{48.00bp}{\centering \fsm{$z_2\!-\!r_{\mathrm{act}}$}}}
    \put(93.00,28.00){\parbox{22.00bp}{\centering \fsm{$z_2$}}}
    \put(118.00,28.00){\parbox{48.00bp}{\centering \fsm{$z_2\!+\!r_{\mathrm{act}}$}}}
    \put(155.00,28.00){\parbox{34.00bp}{\centering \fsm{$Z_{\mathrm{cut}}$}}}
    \put(33.00,9.00){\parbox{168.00bp}{\centering \axlbl{Pre-activation $z$}}}
    \put(241.00,192.00){\parbox{214.00bp}{\centering \ptitle{b}{Two-phase epoch trajectory}}}
    \put(263.12,156.00){\parbox{70.00bp}{\centering \fsmbf{Phase~I}}}
    \put(342.12,156.00){\parbox{84.00bp}{\centering \fsmbf{Phase~II}}}
    \put(344.24,142.12){\parbox{86.00bp}{\raggedright \fsmbf{Gram $\sigma_{\min}$}}}
    \put(392.00,89.00){\parbox{36.00bp}{\raggedleft \fsm{$\mu_{\mathrm{act}}$}}}
    \put(360.24,88.00){\parbox{38.00bp}{\raggedright \fsm{$\mathcal{L}_{\mathrm{CE}}$}}}
    \put(224.00,60.50){\parbox{34.00bp}{\raggedleft \fsm{$\varepsilon_{\mathrm{goal}}$}}}
    \put(255.00,28.00){\parbox{20.00bp}{\centering \fsm{$0$}}}
    \put(322.24,28.00){\parbox{24.00bp}{\centering \fsm{$E_1$}}}
    \put(394.20,28.00){\parbox{28.00bp}{\centering \fsm{$\tau_{\mathrm{ep}}$}}}
    \put(264.00,9.00){\parbox{168.00bp}{\centering \axlbl{Epoch $e$}}}%
  \end{picture}\hss}\vss}%
\endgroup

%% file: chapters/ch16_finite_ratchet_enclosure/index.tex
\section{Ratchet Enclosure}
\label{sec:ratchet-enclosure-chapter}

Chapter~\ref{sec:antilazy-ratchet-metric} solved the finite-width training trajectory $\theta_0 \to \theta_{\tau_{\mathrm{ep}}}$ from data-blind Rademacher initialization. That analysis covered unregularized, projection-free epoch-partition CE-SGD on plain~\textup{(\textbf{M1})+(\textbf{M2})} stacks of depth $2 \le L \le L_{\max}$ with quasi-monotone activations $\JMk{k_*}^{\mathrm{qm}}(\varepsilon_{\mathrm{dip}})$. It discharged empirical arrival $\mathcal{L}_{\mathrm{CE}}(\theta_{\tau_{\mathrm{ep}}}) \le \varepsilon_{\mathrm{goal}}$, bilateral cone retention, active-bulk survival, class margins $\gamma_{\mathrm{tr}}$, and within-valley Dirichlet contraction (Theorem~\ref{thm:ch10-autonomous-m2-cesgd} and Proposition~\ref{prop:ch15-spatial-snr-converse}\textup{(1)}). On zero-centroid distributions ($X_{\mathrm{val}} = 0$, $\Delta\Sigma_{\mathrm{val}} \neq 0$), Phase-$0$ second-jet contrast birth and Rademacher power amplification fold disconnected sub-valleys onto Layer-$1$ class fibers ($\sigma_{\min}(\hat{H}_{1,\mathrm{val}}) > 0$) before unfrozen Ratchet descent closes the trajectory (Section~\ref{sec:ch15-unfrozen-ratchet}, Proposition~\ref{prop:ch15-phase-zero-birth}, and Theorems~\ref{thm:ch15-unfrozen-euler-ratchet}--\ref{thm:ch15-multimodal-power-folding}).

Once the stopped endpoint $\theta_{\tau_{\mathrm{ep}}}$ is known, statistical generalization theory changes character. Classical uniform convergence bounds the worst-case supremum $\sup_{\theta \in \Theta}|L_{\mathrm{test}}(\theta) - L_{\mathrm{tr}}(\theta)|$ because the optimizer endpoint remains unresolved. In overparameterized networks ($m \gg N$) capable of memorizing random labels, that supremum becomes vacuous \cite{arXiv:1611.03530,arXiv:1906.08034}. Evaluating the single stopped predictor $f_{\theta_{\tau_{\mathrm{ep}}}}$ directly against the observer-side valley Data Laplacian replaces uniform convergence with \emph{Ratchet Enclosure}: finite-$(m, N, \tau_{\mathrm{ep}})$ pathwise inequalities enclosing both quotient training risk and unseen population test risk on arbitrary finite populations and continuous Borel laws $\pi$ without hypothesis-space suprema or ambient meshes. Its population risk bound carries an explicit within-valley dispersion floor governed by $\sigma_{\parallel,\pi}^2$ and $\sigma_{\perp,\pi}^2$, with transverse dispersion damped geometrically across depth $L$ whenever $0 \le c_{\mathrm{trans}} < \lambda_{\mathrm{coh}}$ (and total Perron gain $\lambda_+^{\mathrm{wc}} < \lambda_{\mathrm{coh}}$ on residual skips $\alpha_{\mathrm{skip},\ell} > 0$ or non-uniform stage gains; see the discussion after Proposition~\ref{prop:ch16-wall2-eintra}).

Section~\ref{sec:ratchet-enclosure-paradigm} and Table~\ref{tab:uniform-vs-ratchet-enclosure} formulate this shift. Section~\ref{sec:ratchet-unseen-test-generalization} establishes measure-weighted test-risk enclosure under Multiplicative Chernoff valley coverage $N = \Omega(M_{\mathrm{val}} \log(M_{\mathrm{val}}/\delta_{\mathrm{data}}))$ (Lemma~\ref{lem:ch16-macro-valley-concentration} and Theorem~\ref{thm:ch10-unseen-test-generalization}), and Propositions~\ref{prop:ch16-effective-lipschitz-borel}--\ref{prop:ch16-snr-bridge} close intra-valley dispersion $\mathcal{E}_{\mathrm{intra}}(\tau_{\mathrm{ep}})$ through Borel measurability, the $2 \times 2$ anisotropic spatial filter, $t = 0$ Perron discharge, and $0$-homogeneous $\mathrm{SNR}_T^{-1}$ readout cancellation. Corollary~\ref{cor:ch16-end-to-end-ratchet} composes autonomous multi-layer~\textup{(\textbf{M1})+(\textbf{M2})} epoch-partition CE-SGD arrival with unseen test-risk transfer at the $(d, r_{\mathrm{low}}, r_{\mathrm{cell}})$-free threshold $N_{\min}^{\mathrm{macro}}$, Corollary~\ref{cor:ch16-equal-rate-macroscopic-enclosure} routes Main Theorem~I\textup{(1)}'s phase-free $1 : 1$ equal-rate positively homogeneous $\JMk{3}$ trajectory directly to zero unseen test margin error on macroscopic $\Theta(\|\mu\|_2)$ antipodal balls, and Corollary~\ref{cor:ch16-multimodal-folding-enclosure} discharges zero-centroid $M_{\mathrm{val}} = 2^P + 1 > C = 2$ multimodal distributions via dynamical $2^P \to C$ valley fusion in $(d, 2^P)$-free sample complexity. Chapter~\ref{sec:dimensional-collapse} then develops the resulting three-stage dimensional collapse alongside its flat-spectrum converse, preparing Chapter~\ref{sec:necessity-sufficiency}.

In Section~\ref{sec:intro-glossary}'s epistemic classification, Lemmas~\ref{lem:ch16-valley-test-ceiling}, \ref{lem:ch16-macro-valley-concentration}, \ref{lem:ch16-macro-valley-sample-cert}, and~\ref{lem:ch16-l2-markov-bulk-tail}, Proposition~\ref{prop:ch16-snr-bridge}, and Corollary~\ref{cor:ch16-moment-concentration} are \textbf{[Unconditional Identity]} results. Theorem~\ref{thm:ch10-unseen-test-generalization}, Propositions~\ref{prop:ch16-effective-lipschitz-borel}, \ref{prop:ch16-wall2-eintra}, and~\ref{prop:ch16-t0-perron-discharge}, and Corollaries~\ref{cor:ch16-end-to-end-ratchet} and~\ref{cor:ch16-multimodal-folding-enclosure} are \textbf{[Conditional Regime Dynamics]} results, whereas Corollary~\ref{cor:ch16-equal-rate-macroscopic-enclosure} is a \textbf{[Full Trajectory Discharge]} result (Appendices~\ref{app:proofs}--\ref{app:lean-index}).

\input{chapters/ch16_finite_ratchet_enclosure/s01_from_uniform_convergence_to_ratchet_enclosure}
\input{chapters/ch16_finite_ratchet_enclosure/s02_valley_laplacian_test_enclosure}

%% file: chapters/ch16_finite_ratchet_enclosure/s01_from_uniform_convergence_to_ratchet_enclosure.tex
\subsection{Beyond Uniform Convergence}
\label{sec:ratchet-enclosure-paradigm}

Classical generalization theory guards against overfitting via the worst-case gap $\sup_{\theta \in \Theta}\allowbreak|L_{\mathrm{test}}(\theta) - L_{\mathrm{tr}}(\theta)|$ as $N, t \to \infty$. That strategy is forced whenever the optimization path $\theta_0 \to \theta_{\tau_{\mathrm{ep}}}$ is treated as a black box. Without resolving which predictor gradient descent reaches, a generalization bound must cover the worst low-training-error parameter in $\Theta$. When $m \gg N$, the same network realizes both smooth valley classifiers and zero-error random-label memorizers \cite{arXiv:1611.03530,arXiv:1906.08034}. VC dimension, $\varepsilon$-covering nets, and Rademacher complexity bounds therefore turn vacuous.

Adjacent frameworks retain variants of this bottleneck. Classical PAC-Bayes bounds \cite{mcallester1999pac} replace worst-case suprema with prior-dependent KL penalties. Norm-based \cite{neyshabur2015norm} and spectrally normalized margin bounds \cite{arXiv:1706.08498} retain Rademacher or covering complexity scaled by products of layer operator norms. Nonvacuous empirical PAC-Bayes certificates \cite{arXiv:1703.11008} still evaluate posterior--prior KL divergence rather than solving the discrete trajectory, while spectral contrastive analyses on augmentation graphs \cite{haochen2021provable} assume exact objective minimizers.

Chapter~\ref{sec:antilazy-ratchet-metric} solved the space--time trajectory $\theta_0 \to \theta_{\tau_{\mathrm{ep}}}$ directly, including single-stage transverse Dirichlet contraction (Proposition~\ref{prop:ch15-spatial-snr-converse}\textup{(1)}) and unfrozen moving-frame descent (Theorem~\ref{thm:ch15-unfrozen-euler-ratchet}). Scale-Native Analysis accordingly replaces both halves of uniform convergence with \emph{Ratchet Enclosure}.

\paragraph{From uniform suprema to the stopped predictor $\theta_{\tau_{\mathrm{ep}}}$.}
Theorem~\ref{thm:ch10-autonomous-m2-cesgd} certifies the single stopped~\textup{(\textbf{M1})+(\textbf{M2})} predictor $f_{\theta_{\tau_{\mathrm{ep}}}}$ under deterministic epoch-partition CE-SGD. It guarantees rank-$r_{\mathrm{task}}$ bilateral cone retention, bulk valley margins $\ge \gamma_{\mathrm{tr}}^{\mathrm{bulk}}$, and orthogonal dispersion annihilation $V^\top H_\perp = 0$. Generalization is evaluated directly at $f_{\theta_{\tau_{\mathrm{ep}}}}$ without taking a worst-case supremum over $\Theta$.

\paragraph{From Convergence ($N, t \to \infty$) to Enclosure (finite $(\mathbf{m}, N, \tau_{\mathrm{ep}})$).}
Finite samples and finite training horizons never drive observation noise or intra-valley dispersion to zero. Asymptotic convergence gives way to finite-$(\mathbf{m}, N, \tau_{\mathrm{ep}})$ inequalities that enclose quotient training loss below $\varepsilon_{\mathrm{goal}}$ and unseen population test risk inside an explicit transverse dispersion floor.

No finite sample can constrain test regions decoupled from training support ($K(x_{\mathrm{tr}}, x_{\mathrm{test}}) = 0$). We state the irreducible data premise explicitly as low-rank valley geometry~\textup{(\textbf{T1})}. Let $\pi$ be an arbitrary Borel probability measure on $\mathbb{R}^d$, covering both discrete laws and non-atomic continuous laws such as Lebesgue measure on $[0, 1]^d$. Partition $\mathbb{R}^d$ into $M_{\mathrm{val}} = \sum_{c=1}^C M_c^{\mathrm{val}}$ Borel-measurable \emph{macro-valleys} $\{V_{c,a}\}$. Canonically, the class-fiber partition ($M_{\mathrm{val}} = C$, $V_c := \{x \in \mathbb{R}^d : y(x) = c\}$) assigns one uncut pure-label fiber per class without an ambient box grid, while zero-centroid multimodal tasks ($M_{\mathrm{val}} > C$) fold dynamically onto $C$ Layer-$1$ class fibers via Rademacher second-jet amplification ($2^P \to C$, Corollary~\ref{cor:ch16-multimodal-folding-enclosure}). On class fibers, each valley carries mass $\pi_{\mathrm{val}}(c) := \pi(V_c) \ge \pi_{\min,\pi} > 0$, finite second moment $R_{X,\pi}^2$, and orthogonal spreads $(\sigma_{\parallel,\pi}^2, \sigma_{\perp,\pi}^2)$ along $U_{\mathrm{low}} \oplus U_{\mathrm{low}}^\perp$, yielding the $(d, r_{\mathrm{low}}, r_{\mathrm{cell}})$-free sample threshold $N \ge N_{\min}^{\mathrm{macro}}$ (Corollary~\ref{cor:ch16-end-to-end-ratchet}).

Crucially, $\{V_c\}_{c=1}^C$ requires no ambient $\mathbb{R}^d$ mesh. When transverse gain $c_{\mathrm{trans}}$ stays strictly below coherent signal gain $\lambda_{\mathrm{coh}}$ with small cross-coupling $\eta_{\mathrm{c}}$, Proposition~\ref{prop:ch16-wall2-eintra}'s width-normalized $2 \times 2$ anisotropic spatial filter contracts uncovered transverse dispersion across finite depth $2 \le L \le L_{\max}$ at geometric rate $(c_{\mathrm{trans}}/\lambda_{\mathrm{coh}})^{2(L-1)}$ up to $\eta_{\mathrm{c}}^2$-scaled Perron cross-leakage, certified from $t = 0$ by Proposition~\ref{prop:ch16-t0-perron-discharge}. Transverse spread $\sigma_{\perp,\pi} \gg \sigma_{\parallel,\pi}$ is therefore absorbed without refining macro-valleys into an $\varepsilon^{-d}$ grid. On the hypothesis-space side, Ratchet Enclosure eliminates $\sup_{\theta \in \Theta}|L_{\mathrm{test}}(\theta) - L_{\mathrm{tr}}(\theta)|$, VC dimension, function-space covering nets, Rademacher complexity, operator-norm products $\prod_\ell \|A_\ell\|_{\mathrm{op}}$, and $N \to \infty$ asymptotics (Table~\ref{tab:uniform-vs-ratchet-enclosure}).

\begin{table}[ht]
\centering
\small
\setlength{\tabcolsep}{6pt}
\renewcommand{\arraystretch}{1.30}
\caption{Classical asymptotic uniform convergence versus finite \emph{Ratchet Enclosure}.}
\label{tab:uniform-vs-ratchet-enclosure}
\begin{tabular}{@{}>{\raggedright\arraybackslash}p{0.19\textwidth}>{\raggedright\arraybackslash}p{0.36\textwidth}>{\raggedright\arraybackslash}p{0.39\textwidth}@{}}
\toprule
Comparison Axis & Classical Uniform Convergence & Ratchet Enclosure (This Work) \\
\midrule
\textbf{Evaluation target} & Worst-case $\sup_{\theta \in \Theta}|L_{\mathrm{test}} - L_{\mathrm{tr}}|$ via VC, covering, or Rademacher bounds. & Single stopped~\textup{(\textbf{M1})+(\textbf{M2})} endpoint $f_{\theta_{\tau_{\mathrm{ep}}}}$: unseen test-risk enclosure without hypothesis-space suprema, VC, or Rademacher bounds; margins $\ge \gamma_{\mathrm{tr}}^{\mathrm{bulk}}$ and $V^\top H_\perp = 0$. \\
\addlinespace[3.5pt]
\textbf{Training dynamics} & Continuum $\eta \to 0$, $m \to \infty$; unsigned Gr\"onwall $\exp(C\eta T)$ bounds. & Discrete steps at finite $(\mathbf{m}, N, \tau_{\mathrm{ep}})$; loss $\le \varepsilon_{\mathrm{goal}}$ above $\varepsilon_{\mathrm{floor}}^{\mathrm{aniso}}$; zero test error on macroscopic $\Theta(\|\mu\|_2)$ balls (equal-rate $\JMk{3}$). \\
\addlinespace[3.5pt]
\textbf{Depth and dispersion} & Depth-exponential operator products $\prod_\ell \|A_\ell\|_{\mathrm{op}}$ across layers. & Anisotropic $(c_{\mathrm{trans}}/\lambda_{\mathrm{coh}})^{2(L-1)}$ filter with $\eta_{\mathrm{c}}$-scaled Perron leakage and $0$-homogeneous $\mathrm{SNR}_T^{-1}$ transfer. \\
\addlinespace[3.5pt]
\textbf{Test distribution} & Asymptotic $N \to \infty$ i.i.d.\ decay over unconstrained classes. & Arbitrary finite populations or Borel $\pi$ on $\mathbb{R}^d$; $(d, r_{\mathrm{low}}, r_{\mathrm{cell}})$-free $N_{\min}^{\mathrm{macro}}$ on $M_{\mathrm{val}} = C$ fibers and $2^P \to C$ valley fusion. \\
\bottomrule
\end{tabular}
\end{table}

\begin{figure}[ht]
\centering
\resizebox{0.98\textwidth}{!}{\input{figures/fig24_macro_valley_enclosure.tex}}
\caption{Mesh-free geometry of Ratchet Enclosure: \textbf{(a)}~a classical uniform $\varepsilon$-net partitions input space into $(R/\delta)^d$ fine cells, leaving most cells empty at finite sample size $N$; \textbf{(b)}~class-fiber ($M_{\mathrm{val}} = C$) or macro-valley enclosure keeps the class fibers $V_1, \dots, V_C$ intact (illustrated for $M_{\mathrm{val}} = C = 2$), tolerating longitudinal spread $\delta_\parallel$ while anisotropic spatial filtering ($c_{\mathrm{trans}} < \lambda_{\mathrm{coh}}$ with $\eta_{\mathrm{c}}^2 \ll 1$ across $L \le L_{\max}$) contracts transverse dispersion $\delta_\perp$ toward the empirical valley centroids $\hat{x}_c^\mu$.}
\label{fig:macro-valley-enclosure}
\end{figure}
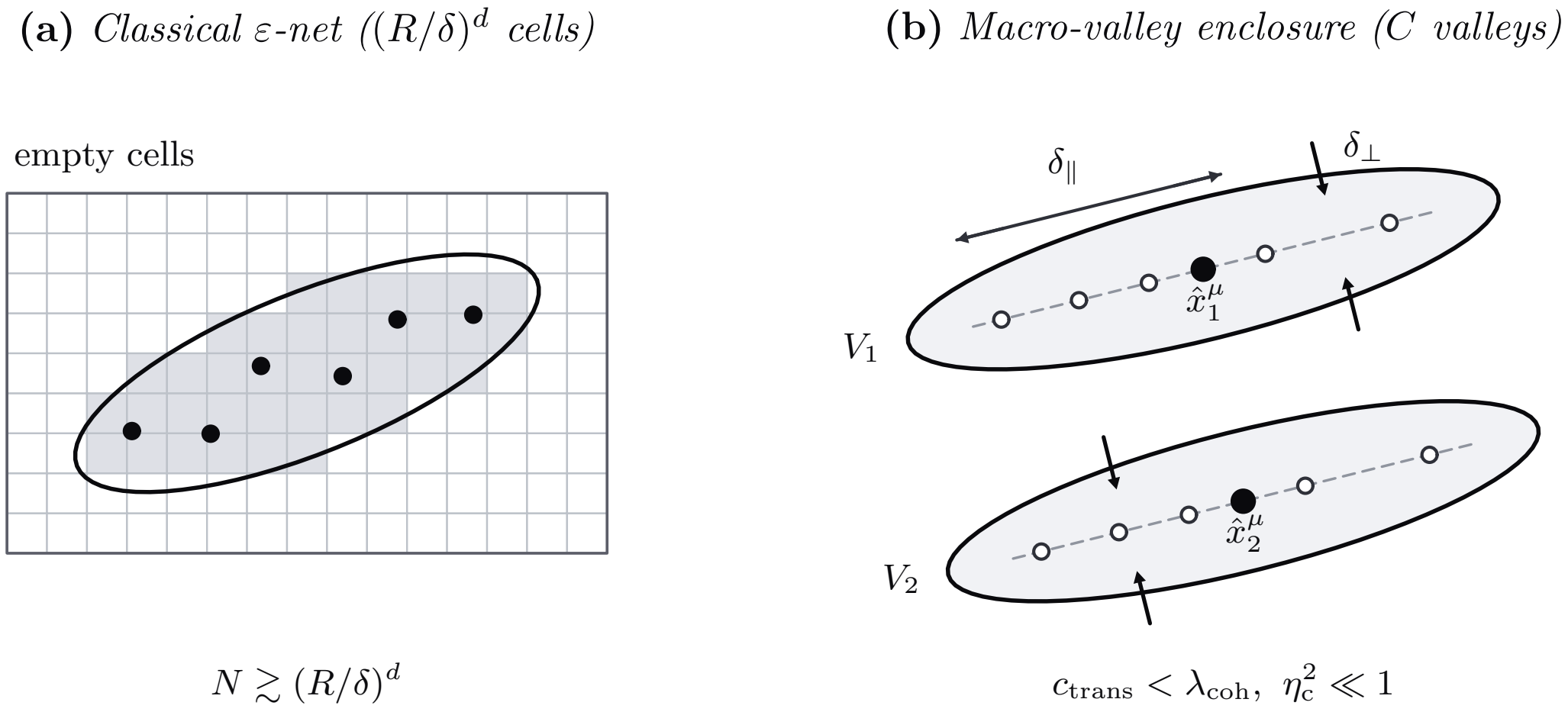

Table~\ref{tab:uniform-vs-ratchet-enclosure} summarizes the structural contrast, and Figure~\ref{fig:macro-valley-enclosure} compares isotropic $\varepsilon$-net meshing against uncut class-fiber ($M_{\mathrm{val}} = C$) enclosure. At finite $(m, N, \tau_{\mathrm{ep}})$, Ratchet Enclosure encloses unseen population test risk on arbitrary finite populations and continuous Borel laws $\pi$ without hypothesis-space suprema or ambient meshes, carrying an explicit within-valley dispersion floor governed by $\sigma_{\parallel,\pi}^2$ and $\sigma_{\perp,\pi}^2$ (with transverse dispersion damped geometrically across depth $L$ whenever $0 \le c_{\mathrm{trans}} < \lambda_{\mathrm{coh}}$, and total Perron gain $\lambda_+^{\mathrm{wc}} < \lambda_{\mathrm{coh}}$ on residual skip branches $\alpha_{\mathrm{skip},\ell} > 0$ or non-uniform stage gains). Section~\ref{sec:ratchet-unseen-test-generalization} evaluates the stopped predictor across sub-class macro-valley kernels ($M_{\mathrm{val}} > C$) and canonical class-fiber $L^2(\pi)$-Markov partitions ($M_{\mathrm{val}} = C$) for arbitrary Borel laws $\pi$ on $\mathbb{R}^d$ (Theorem~\ref{thm:ch10-unseen-test-generalization}), closes intra-valley dispersion $\mathcal{E}_{\mathrm{intra}}(\tau_{\mathrm{ep}})$ in Propositions~\ref{prop:ch16-effective-lipschitz-borel}--\ref{prop:ch16-snr-bridge}, and composes trajectory arrival with unseen test transfer in Corollaries~\ref{cor:ch16-end-to-end-ratchet}, \ref{cor:ch16-equal-rate-macroscopic-enclosure}, and~\ref{cor:ch16-multimodal-folding-enclosure}. Chapter~\ref{sec:dimensional-collapse} then extracts the three-stage dimensional collapse, and Chapter~\ref{sec:necessity-sufficiency} pairs joint sufficiency with failure witnesses across all three structural pillars.

\begin{example}[Running Example (Part~IV): Transverse Noise Collapse]
\label{ex:part4-anisotropic-100d}
Close the running compass from Section~\ref{sec:intro-jet} with input $x = (x_\parallel, x_\perp) \in \mathbb{R}^2$. Here $x_\parallel$ aligns with the valley label ($D_{\mathrm{Lap}} \ll 1$ in Example~\ref{ex:part2-four-point-dlap}) with variance $\sigma_\parallel^2 = 0.01$, while $x_\perp$ is an orthogonal nuisance axis with variance $\sigma_0^2 = 0.1$. Feed $x$ into a depth-$L = 3$ twin-unit filter stage instantiating the decoupled pure-transverse specialization ($\eta_{\mathrm{c}} = 0$, $b_1 = 0$) of Proposition~\ref{prop:ch16-wall2-eintra} with $\lambda_{\mathrm{coh}} = 1.0$, $c_{\mathrm{trans}} = 0.2$, and $\hat{c}_{\mathrm{trans},1} = 1$.

In the $d = 2$ compass ($1$ task and $1$ nuisance axis), $c_{\mathrm{trans}} = 0.2 < \lambda_{\mathrm{coh}} = 1.0$. Two transitions ($L - 1 = 2$) shrink the nuisance coordinate by $0.2^2 = 0.04$ in amplitude and $0.2^4 = 0.0016$ in variance ($\sigma_0^2 = 0.1 \mapsto 0.00016$). Meanwhile, the task coordinate remains $O(1)$ and unseen risk is governed directly by valley-aligned label geometry ($D_{\mathrm{Lap}} \ll 1$, Theorem~\ref{thm:ch10-unseen-test-generalization}).

Now scale to $d = 100$ with $1$ task axis and $99$ orthogonal nuisance axes carrying $\sigma_0^2 = 0.1$ each. Total transverse variance grows to $\sigma_\perp^2 = 99 \times 0.1 = 9.9$, which is $990\times$ larger than $\sigma_\parallel^2 = 0.01$. Comparing an isotropic box cover of $[-0.5, 0.5]^{100}$ at resolution $\delta = 0.2$ against the same $L = 3$ filter gives
\begin{align*}
  M_{\mathrm{iso}} &\;\ge\; (1/0.2)^{100} = 5^{100} \approx 7.89 \times 10^{69}, \\
  (c_{\mathrm{trans}}/\lambda_{\mathrm{coh}})^{2(L-1)}\sigma_\perp^2
    &\;=\; 0.2^{4} \times 9.9 = 0.0016 \times 9.9 = 0.01584.
\end{align*}
The isotropic grid is vacuous, whereas two uncut class valleys ($M_{\mathrm{val}} = C = 2$) at depth $L = 3$ apply a $625\times$ contraction. They crush $\sigma_\perp^2 = 9.9$ down to $0.01584$, comparable to the $1$-D signal variance $0.01$. Including Proposition~\ref{prop:ch16-wall2-eintra}'s pure-transverse prefactor $2\lambda_{\mathrm{coh}}^{-2}\hat{c}_{\mathrm{trans},1}^2 = 2$ yields $0.03168$, still a $312.5\times$ reduction.
\end{example}

%% file: figures/fig24_macro_valley_enclosure.tex
\begingroup
\linespread{1.0}\selectfont\normalfont\normalsize
\setlength{\unitlength}{1pt}%
\setlength{\parindent}{0pt}%
\definecolor{ink}{rgb}{0.04,0.04,0.05}%
\definecolor{slate}{rgb}{0.18,0.19,0.22}%
\definecolor{muted}{rgb}{0.24,0.25,0.28}%
\providecommand{\partsc}[1]{}\renewcommand{\partsc}[1]{{\small\color{slate}P{\scriptsize\kern0.05em A\kern0.05em R\kern0.05em T}~#1}}%
\providecommand{\partch}[1]{}\renewcommand{\partch}[1]{{\scalebox{0.90}{\small\itshape\color{slate} #1}}}%
\providecommand{\partnm}[1]{}\renewcommand{\partnm}[1]{{\small\bfseries\color{ink} #1}}%
\providecommand{\ptitle}[2]{}\renewcommand{\ptitle}[2]{{\small\textbf{(#1)}\ \textit{#2}}}%
\providecommand{\flbl}[1]{}\renewcommand{\flbl}[1]{{\small #1}}%
\providecommand{\fbf}[1]{}\renewcommand{\fbf}[1]{{\small\bfseries #1}}%
\providecommand{\fit}[1]{}\renewcommand{\fit}[1]{{\scalebox{0.90}{\small\itshape\color{slate} #1}}}%
\providecommand{\axlbl}[1]{}\renewcommand{\axlbl}[1]{{\footnotesize\color{slate} #1}}%
\providecommand{\fsm}[1]{}\renewcommand{\fsm}[1]{{\footnotesize #1}}%
\providecommand{\fsmbf}[1]{}\renewcommand{\fsmbf}[1]{{\footnotesize\bfseries #1}}%
\vbox to 216.00bp{\hbox to 456.00bp{\color{ink}%
  \begin{picture}(456.00,216.00)(0,0)%
    \put(0,0){\includegraphics[width=456.00bp,height=216.00bp]{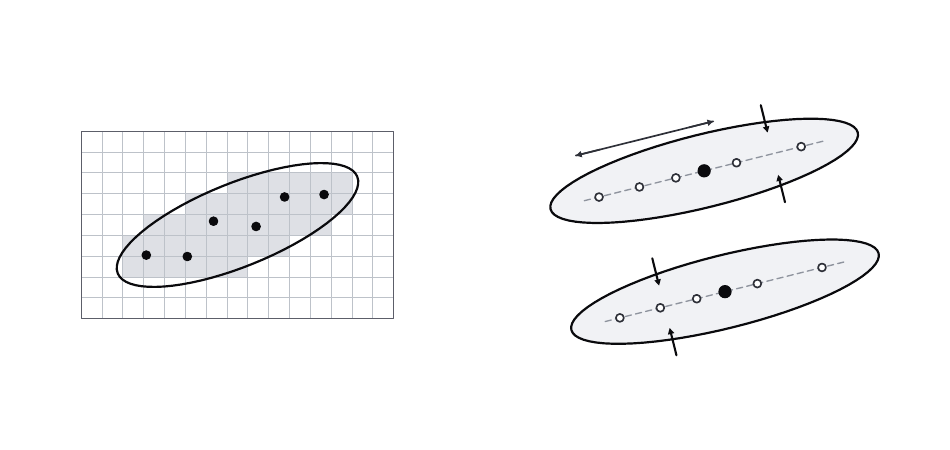}}%
    \put(7.00,192.00){\parbox{214.00bp}{\centering \ptitle{a}{Classical $\varepsilon$-net ($(R/\delta)^d$ cells)}}}
    \put(41.00,160.00){\parbox{96.00bp}{\raggedright \fsm{empty cells}}}
    \put(34.00,28.00){\parbox{160.00bp}{\centering \fsmbf{$N \gtrsim (R/\delta)^d$}}}
    \put(235.00,192.00){\parbox{218.00bp}{\centering \ptitle{b}{Macro-valley enclosure ($C$ valleys)}}}
    \put(236.26,112.11){\parbox{22.00bp}{\raggedleft \fsmbf{$V_1$}}}
    \put(246.26,54.11){\parbox{22.00bp}{\raggedleft \fsmbf{$V_2$}}}
    \put(290.39,157.54){\parbox{28.00bp}{\centering \fsm{$\delta_\parallel$}}}
    \put(374.39,162.66){\parbox{28.00bp}{\raggedright \fsm{$\delta_\perp$}}}
    \put(324.00,123.50){\parbox{32.00bp}{\centering \fsm{$\hat{x}_1^\mu$}}}
    \put(334.00,65.50){\parbox{32.00bp}{\centering \fsm{$\hat{x}_2^\mu$}}}
    \put(250.00,28.00){\parbox{188.00bp}{\centering \fsmbf{$c_{\mathrm{trans}} < \lambda_{\mathrm{coh}},\ \eta_{\mathrm{c}}^2 \ll 1$}}}%
  \end{picture}\hss}\vss}%
\endgroup

%% file: chapters/ch16_finite_ratchet_enclosure/s02_valley_laplacian_test_enclosure.tex
\subsection{Unseen Test-Risk Enclosure}
\label{sec:ratchet-unseen-test-generalization}

How does a stopped~\textup{(\textbf{M1})+(\textbf{M2})} endpoint $\theta_\tau$ convert empirical margins into an unseen test-risk bound without uniform convergence or operator-norm products $\prod_\ell \|A_\ell\|_{\mathrm{op}}$? The argument works directly in logit space on centered predictions $\bar{f}$, which are invariant to Dinh parameter rescalings and common-mode shifts. Smoothness is measured strictly through the observer-side valley affinity kernel $K(x, x')$ rather than ambient Euclidean parameter perturbations. Evaluating the self-quenched endpoint $f_{\theta_\tau}$ (Chapter~\ref{sec:hyperbolic-coupled-chapter}, Theorems~\ref{prop:ch10-bilateral-cones-horizon} and~\ref{thm:ch10-bregman-margin-loss}) against $K$ yields a depth-$L$-free and width-$m$-free \emph{Ratchet Enclosure}.

\subsubsection{Measure-Weighted Valley-Laplacian Test-Risk Enclosure}

Fix $C \ge 2$ classes and a measurable input domain $X$ such as $\mathbb{R}^d$. Let $y : X \to \{1, \dots, C\}$ be a measurable ground-truth label map and $0 \le K(x, x') \le K_{\max}$ a symmetric measurable affinity kernel. Let $\mu$ and $\nu$ be finite nonnegative Borel measures on $X$, and consider measurable maps $f, g : X \to \mathbb{R}^C$ with $g \in L^2(\mu) \cap L^2(\nu)$ so all integrals below are finite.

\begin{definition}[Centered Logits, Margin, and Kernel Dirichlet Energy]
\label{def:ch14-valley-test-dirichlet}
For any predictor $f : X \to \mathbb{R}^C$, logit vector $z \in \mathbb{R}^C$, and threshold $\gamma \in \mathbb{R}$, define the \emph{centered logits} $\bar{f} : X \to \mathbb{R}^C$ and \emph{multiclass margin} by
\[
  \bar{f}_c(x) \;:=\; f_c(x) - \frac{1}{C}\sum_{k=1}^C f_k(x),
  \qquad
  \gamma_{\mathrm{margin}}(z, y) \;:=\; z_y - \max_{c \neq y} z_c.
\]
Define the \emph{bilinear kernel Dirichlet energy}, \emph{self-energy}, \emph{variance}, and \emph{margin risk} by
\begin{align*}
  \mathcal{E}_{\mu,\nu}(g) &\;:=\; \int_{X \times X} K(x, x')\,\|g(x) - g(x')\|_2^2\,\mathrm{d}\mu(x)\,\mathrm{d}\nu(x'), \\
  \mathcal{E}_\mu(g) &\;:=\; \tfrac{1}{2}\,\mathcal{E}_{\mu,\mu}(g), \qquad
  \mathrm{Var}_\mu(g) \;:=\; \tfrac{1}{2}\int_{X \times X}\|g(x) - g(x')\|_2^2\,\mathrm{d}\mu(x)\,\mathrm{d}\mu(x'), \\
  \widehat{\mathcal{R}}_\gamma(f, \nu) &\;:=\; \int_X \mathbf{1}\bigl\{\gamma_{\mathrm{margin}}(f(x'), y(x')) \le \gamma\bigr\}\,\mathrm{d}\nu(x'),
\end{align*}
and set $\mathcal{R}_{\pi,\gamma}(f) := \widehat{\mathcal{R}}_\gamma(f, \pi)$ for any Borel probability measure $\pi$ on $X$.
\end{definition}

By construction, $\sum_{c=1}^C \bar{f}_c(x) = 0$ and $\gamma_{\mathrm{margin}}(\bar{f}(x), y(x)) = \gamma_{\mathrm{margin}}(f(x), y(x))$. When $X$ is finite or $\mu, \nu$ are finitely supported, every integral reduces to a finite sum $\sum_{x, x' \in X} \mu(x)\nu(x')(\cdots)$. For any continuous or discrete Borel probability measure $\pi$ on $X$, we write $\mathbb{E}_{x \sim \pi}[\cdot] = \int_X (\cdot)\,\mathrm{d}\pi(x)$.

\begin{definition}[Macro-Valley and Class-Fiber Partitions]
\label{def:ch16-macro-valley-partition}
Let $\pi$ be a Borel probability measure on $X$. A \emph{macro-valley partition} is a finite Borel-measurable partition $\{V_{c,a}\}$ ($c \in [C]$, $a \in [M_c^{\mathrm{val}}]$) of $X$ with total count $M_{\mathrm{val}} := \sum_{c=1}^C M_c^{\mathrm{val}}$, indexed as $\{V_a\}_{a=1}^{M_{\mathrm{val}}}$ with assignment map $V : X \to [M_{\mathrm{val}}]$ and masses $\pi_a := \pi(V_a) \ge 0$ ($\sum_{a=1}^{M_{\mathrm{val}}} \pi_a = 1$). The \emph{canonical class-fiber partition} sets $M_c^{\mathrm{val}} = 1$ ($M_{\mathrm{val}} = C$), assigning one uncut pure-label fiber $V_c := \{x \in X : y(x) = c\}$ per class with zero ambient grid; multi-cluster \emph{sub-class macro-valley partitions} satisfy $M_{\mathrm{val}} > C$.
\end{definition}

Whenever $K(x, x') = K_{\mathrm{val}}(V(x), V(x'))$ is macro-valley-constant, every macro-valley function $g(x) = g_V(V(x))$ reduces $\mathcal{E}_\pi(g)$ and $\mathrm{Var}_\pi(g)$ identically to $\pi_a$-weighted finite sums over $[M_{\mathrm{val}}]$.

\begin{remark}[Data-Independent Class-Fiber and Macro-Valley Scope]
\label{rem:ch16-fixed-valley-scope}
The partition $\{V_{c,a}\}$ in Definition~\ref{def:ch16-macro-valley-partition} is fixed \emph{a priori} by $y$ and $\pi$, independently of the realized training sample $\mathcal{D}_N$. Neither the partition nor the valley kernel is fitted to $\mathcal{D}_N$, so evaluating the single stopped predictor $f_{\theta_{\tau_{\mathrm{ep}}}}$ requires no union bound over hypothesis or partition families.
\end{remark}

We first isolate the deterministic transfer from empirical Dirichlet energy to margin risk on a single pure-label valley ($y(x) \equiv y_{\mathrm{val}}$). Fix a probability measure $\mu$ ($\mu(X) = 1$) and a sub-probability measure $\nu$ ($\nu(X) \le 1$) on $X$. Assume kernel coverage $\int_X K(x, x')\,\mathrm{d}\mu(x) \ge \kappa_{\mathrm{cov}} > 0$ for $\nu$-a.e.\ $x'$, empirical Poincar\'e gap $\mathcal{E}_\mu(\bar{f}) \ge \lambda_{\mathrm{tr}}\,\mathrm{Var}_\mu(\bar{f})$ ($\lambda_{\mathrm{tr}} > 0$), and empirical centered mean $\bar{f}_{\mathrm{tr}} := \mathbb{E}_\mu[\bar{f}]$.

\begin{lemma}[Deterministic Valley-Laplacian Margin Transfer]
\label{lem:ch16-valley-test-ceiling}
Under Definition~\ref{def:ch14-valley-test-dirichlet} on a pure-label valley ($y \equiv y_{\mathrm{val}}$) with $0 \le K \le K_{\max}$:
\begin{enumerate}[label=\textup{(\arabic*)},leftmargin=2.2em,itemsep=2pt]
  \item \emph{Factor-$\sqrt{2}$ multiclass transfer:} Every pair $z, z' \in \mathbb{R}^C$ satisfies $|\gamma_{\mathrm{margin}}(z', y) - \gamma_{\mathrm{margin}}(z, y)| \le \sqrt{2}\,\|\bar{z}' - \bar{z}\|_2$, independently of $C$.
  \item \emph{Weight-product-free test ceiling:} Under the coverage and Poincar\'e assumptions above, if $\gamma_{\mathrm{margin}}(\bar{f}_{\mathrm{tr}}, y_{\mathrm{val}}) \ge \gamma_{\mathrm{tr}} > \gamma_{\mathrm{test}}$, then
  \begin{equation}
    \widehat{\mathcal{R}}_{\gamma_{\mathrm{test}}}(f, \nu)
    \;\le\;
    \frac{4}{\kappa_{\mathrm{cov}}(\gamma_{\mathrm{tr}} - \gamma_{\mathrm{test}})^2}
    \Bigl(\mathcal{E}_{\mu,\nu}(\bar{f}) + \frac{K_{\max}}{\lambda_{\mathrm{tr}}}\,\mathcal{E}_\mu(\bar{f})\Bigr).
    \label{eq:unseen-test-risk}
  \end{equation}
\end{enumerate}
\end{lemma}

Next, separate the two sampling identities connecting empirical draws to the population law $\pi$. Let $\mu_\omega \sim \pi^{\otimes N}$ be the training empirical measure, $\mathcal{A}(\omega) = f_{\theta_{\tau(\omega)}}$ any stopped predictor trained on $\mu_\omega$, and $\nu_{\omega'} \sim \pi^{\otimes N'}$ an independent test draw. Given a macro-valley partition $\{V_a\}_{a=1}^{M_{\mathrm{val}}}$ with $\pi_a := \pi(V_a) > 0$, define the pre-training coverage event $\mathcal{E}_{\mathrm{cov}} := \{\mu_\omega(V_a) \in [\frac{1}{2}\pi_a, \frac{3}{2}\pi_a] \text{ for all } a \in [M_{\mathrm{val}}]\}$.

\begin{lemma}[Zero Test-Side Adaptivity and Macro-Valley Concentration]
\label{lem:ch16-macro-valley-concentration}
For any Borel probability measure $\pi$ on $X$ and finite macro-valley partition $\{V_a\}_{a=1}^{M_{\mathrm{val}}}$ with $\pi_a > 0$:
\begin{enumerate}[label=\textup{(\arabic*)},leftmargin=2.2em,itemsep=2pt]
  \item \emph{Zero test-side adaptivity:} Conditioning on $\omega$, independent test draws obey $\mathbb{E}_{\omega'}\allowbreak[\mathcal{E}_{\mu_\omega,\nu_{\omega'}}\allowbreak(\mathcal{A}\allowbreak(\omega))\allowbreak] \allowbreak= \mathcal{E}_{\mu_\omega,\pi}(\mathcal{A}(\omega))$ and $\mathbb{E}_{\omega'}\allowbreak[\widehat{\mathcal{R}}_{\gamma_{\mathrm{test}}}(\mathcal{A}(\omega),\allowbreak \nu_{\omega'})] = \mathcal{R}_{\pi,\gamma_{\mathrm{test}}}(\mathcal{A}(\omega))$.
  \item \emph{Pre-training concentration:} The coverage event $\mathcal{E}_{\mathrm{cov}}$ holds with probability at least
  \[
    \max\!\Bigl(1 - \frac{4}{N}\sum_{a=1}^{M_{\mathrm{val}}} \frac{1 - \pi_a}{\pi_a},\;\; 1 - 2\sum_{a=1}^{M_{\mathrm{val}}} e^{-N\pi_a/12}\Bigr).
  \]
\end{enumerate}
\end{lemma}

Now combine Lemmas~\ref{lem:ch16-valley-test-ceiling} and~\ref{lem:ch16-macro-valley-concentration} on a pure-label valley ($y \equiv y_{\mathrm{val}}$) under an arbitrary Borel probability measure $\pi$ on $X$. Take a macro-valley-constant kernel $K(x, x') = K_{\mathrm{val}}(V(x), V(x'))$ with population coverage $\sum_a \pi_a K_{\mathrm{val}}(a, b) \ge \kappa_{\mathrm{cov},\pi} > 0$ and population Poincar\'e gap $\mathcal{E}_\pi(\bar{f}_V) \ge \lambda_{\mathrm{pop}}\,\mathrm{Var}_\pi(\bar{f}_V)$ ($\lambda_{\mathrm{pop}} > 0$). For a macro-valley reference $\bar{f}_V$, set $\bar{f}_{\mathrm{mean},\mu} := \sum_a \mu_\omega(V_a)\bar{f}_V(a)$ and define the $L^2(\pi)$ intra-valley dispersion
\[
  \mathcal{E}_{\mathrm{intra}}(\tau)
  \;:=\;
  \int_X \|\bar{f}_{\theta_\tau}(x) - \bar{f}_V(V(x))\|_2^2\,\mathrm{d}\pi(x).
\]

\begin{theorem}[Measure-Weighted Class-Fiber and Macro-Valley Test-Risk Enclosure]
\label{thm:ch10-unseen-test-generalization}
Retain the setup above with $\mathcal{E}_{\mathrm{intra}}(\tau) < \infty$. On the coverage event $\mathcal{E}_{\mathrm{cov}}$ of Lemma~\ref{lem:ch16-macro-valley-concentration}, suppose $\gamma_{\mathrm{margin}}(\bar{f}_{\mathrm{mean},\mu}, y_{\mathrm{val}}) \ge \gamma_{\mathrm{tr}}$ and $0 < \Delta_{\mathrm{val}} < \gamma_{\mathrm{tr}} - \gamma_{\mathrm{test}}$. Then both the non-strict margin error $\pi(\{\gamma_{\mathrm{margin}} < \gamma_{\mathrm{test}}\})$ and the strict margin risk $\mathcal{R}_{\pi,\gamma_{\mathrm{test}}}(f_{\theta_\tau}) = \pi(\{\gamma_{\mathrm{margin}} \le \gamma_{\mathrm{test}}\})$ satisfy
\begin{equation}
  \mathcal{R}_{\pi,\gamma_{\mathrm{test}}}(f_{\theta_\tau})
  \;\le\;
  \frac{8}{\kappa_{\mathrm{cov},\pi}(\gamma_{\mathrm{tr}} - \Delta_{\mathrm{val}} - \gamma_{\mathrm{test}})^2}
  \Bigl(4 + \frac{6 K_{\max}}{\lambda_{\mathrm{pop}}}\Bigr)\mathcal{E}_{\mu_\omega}(\bar{f}_V)
  \;+\;
  \frac{2}{\Delta_{\mathrm{val}}^2}\,\mathcal{E}_{\mathrm{intra}}(\tau).
  \label{eq:unseen-test-risk-pop}
\end{equation}
\end{theorem}

On discrete laws $\pi$, $\mathcal{E}_{\mathrm{intra}}(\tau)$ reduces to $\sum_{x \in X}\pi(x)\|\bar{f}_{\theta_\tau}(x) - \bar{f}_V(V(x))\|_2^2$. Theorem~\ref{thm:ch10-unseen-test-generalization} holds on equal footing over both its finite-population ordered-field core ($X$ finite, zero measure-theoretic limits or hypothesis suprema) and arbitrary continuous or discrete Borel probability laws $\pi$ on $\mathbb{R}^d$. Bounds~\eqref{eq:unseen-test-risk} and~\eqref{eq:unseen-test-risk-pop} hold on each pure-label valley, and multiclass risk averages directly across all $C$ classes (Appendix~\ref{app:proofs}).

\paragraph{Canonical class-fiber ($M_{\mathrm{val}} = C$) Markov specialization vs.\ sub-class ($M_{\mathrm{val}} > C$) fusion.}
On the canonical class-fiber partition $M_{\mathrm{val}} = C$ ($M_c^{\mathrm{val}} = 1$, $V_c = y^{-1}(c)$), the reference $\bar{f}_{V_c} := \hat{f}_{V_c}^\mu$ is constant across $V_c$, yielding exact zero inter-fiber Dirichlet energy ($\mathcal{E}_{\mu_{\omega,c}}(\hat{f}_{V_c}^\mu) \equiv 0$) and eliminating $1/\lambda_{\mathrm{pop}}$, $1/\kappa_{\mathrm{cov},\pi}$, $K_{\max}$, and the margin split $\Delta_{\mathrm{val}}$ from~\eqref{eq:unseen-test-risk-pop} altogether. Theorem~\ref{thm:ch10-unseen-test-generalization} thus specializes directly via Lemma~\ref{lem:ch16-valley-test-ceiling}\textup{(1)} and Markov's inequality to the canonical single-fiber ($M_{\mathrm{val}} = C$) enclosure $\mathcal{R}_{\pi,\gamma_{\mathrm{test}}}(f_{\theta_\tau}) \le \frac{2}{(\gamma_{\mathrm{tr}} - \gamma_{\mathrm{test}})^2}\,\mathcal{E}_{\mathrm{intra}}(\tau)$ on each covered class fiber, with quantitative decay carried by Proposition~\ref{prop:ch16-wall2-eintra}'s anisotropic dispersion filter and Proposition~\ref{prop:ch16-snr-bridge}'s $0$-homogeneous $\mathrm{SNR}_T^{-1}$ cancellation. Sub-class macro-valley partitions ($M_{\mathrm{val}} > C$) enter on zero-centroid multimodal distributions ($X_{\mathrm{val}}(\pi) = 0$, such as XOR or $2^P$ antipodal clusters), where a single class splits across disconnected Euclidean pockets whose opposite-class means cancel, leaving $O(1)$ inter-pocket spread along the signal axes in input space and flooring every affine classifier at logistic loss $\ge \log 2$. Resolving those pockets statically in input space requires a sub-class partition $M_{\mathrm{val}} > C$ that pays the inter-valley Valley-Laplacian term in~\eqref{eq:unseen-test-risk-pop}, whereas nonlinear Layer-$1$ second-jet power amplification ($\Delta\Sigma_{\mathrm{val}}(\pi) \neq 0$) folds all pockets of each class onto one separated Layer-$1$ representation so terminal enclosure returns to $M_{\mathrm{val}} = C$ ($2^P + 1 \to C$, Corollary~\ref{cor:ch16-multimodal-folding-enclosure}).

\subsubsection{Anisotropic Intra-Valley Dispersion Closure}

Theorem~\ref{thm:ch10-unseen-test-generalization} reduces unseen population test risk to the intra-valley dispersion $\mathcal{E}_{\mathrm{intra}}(\tau)$, together with the inter-valley term when $M_{\mathrm{val}} > C$. We close $\mathcal{E}_{\mathrm{intra}}(\tau)$ in four steps: effective-Lipschitz Borel/$L^2(\pi)$ measurability, the $2 \times 2$ anisotropic spatial filter, $t = 0$ Perron discharge on $\Omega_{\mathrm{good}}$, and the $0$-homogeneous $\mathrm{SNR}_T^{-1}$ readout bridge.

Notice why $L_{\mathrm{eff}}(\tau)$ appears in the first step. On continuous $\mathbb{R}^d$, Lebesgue--Borel integration requires verifying that the stopped network is Borel measurable and square-integrable under $\pi$. Finite effective Lipschitzness provides that qualitative integrability certificate immediately, whereas quantitative generalization transfer discards isotropic Lipschitz products completely in favor of Proposition~\ref{prop:ch16-wall2-eintra}'s anisotropic $2 \times 2$ filter.

Fix a macro-valley partition $\{V_a\}_{a=1}^{M_{\mathrm{val}}}$ with $\pi(V_a) > 0$ (canonically $M_{\mathrm{val}} = C$, $V_c = \{y = c\}$). Work on an~\textup{(\textbf{M1})+(\textbf{M2})} stack of depth $L = k + 2$ stopped at $\tau \le \tau_{\mathrm{ep}}$. Assume Balanced Ratchet Scale Regime initial bounds $\|A_1(0)\|_{\mathrm{op}} \le \sqrt{m_1}\,\hat{\Lambda}_1(0)$, $\|A_\ell(0)\|_{\mathrm{op}} \le \hat{\Lambda}_\ell(0)$ ($2 \le \ell \le L$), and $\|P_C W_{\mathrm{out}}(0)\|_{\mathrm{op}} \le \hat{\Lambda}_{\mathrm{out}}(0)/\sqrt{m_L}$, with normalized step scales $\hat{\eta}_1 := \eta_1/m_1$, $\hat{\eta}_\ell := \eta_\ell$, and $\hat{\eta}_{\mathrm{out}} := m_L\eta_{\mathrm{out}}$. Let $\hat{\Lambda}_\ell(\tau)$ denote the stopped stage envelopes from $\hat{\Lambda}_\ell(0) + \kappa_{\mathrm{emb},\ell}\sqrt{\hat{\eta}_\ell\tau B_{\mathrm{loss}}}$ (Supporting Lemma~\ref{prop:ch10-energy-ceiling-and-dissipation}\textup{(1)}) or from the cumulative residual drift sum $\Sigma_\tau^{(1/2)}$ (Theorem~\ref{thm:ch10-bregman-margin-loss} and Lemma~\ref{lem:ch15-three-way-split-budget}\textup{(3)}). Define
\[
  L_{\mathrm{eff}}(\tau)
  \;:=\;
  \sqrt{\frac{m_1}{m_L}}\,\hat{\Lambda}_{\mathrm{out}}(\tau)\,L_\sigma\,\hat{\Lambda}_1(\tau)\,
  \prod_{\ell=2}^{L}\bigl(\alpha_{\mathrm{skip},\ell} + \beta_{\mathrm{skip},\ell}\,L_\sigma\,\hat{\Lambda}_\ell(\tau)\bigr).
\]
Set $\bar{f}_V^\pi(a) := \mathbb{E}_{\pi(\cdot \mid V_a)}[\bar{f}_{\theta_\tau}]$, $\hat{f}_V^\mu(a) := \mathbb{E}_{\mu_\omega(\cdot \mid V_a)}[\bar{f}_{\theta_\tau}]$, $\bar{x}_a^\pi := \mathbb{E}_{\pi(\cdot \mid V_a)}[x]$, $\hat{x}_a^\mu := \mathbb{E}_{\mu_\omega(\cdot \mid V_a)}[x]$, and the input valley dispersions
\[
  \begin{aligned}
    \delta_{\mathrm{val}}^2 &\;:=\; \sum_{a=1}^{M_{\mathrm{val}}} \pi(V_a)\mathrm{Var}_{\pi(\cdot \mid V_a)}(x), \\
    \delta_{\mathrm{val},\mathrm{mix}}^2 &\;:=\; \sum_{a=1}^{M_{\mathrm{val}}} \pi(V_a)\Bigl(\mathrm{Var}_{\pi(\cdot \mid V_a)}(x) + \mathrm{Var}_{\mu_\omega(\cdot \mid V_a)}(x) + \|\bar{x}_a^\pi - \hat{x}_a^\mu\|_2^2\Bigr).
  \end{aligned}
\]

\begin{proposition}[Effective-Lipschitz Closure and Borel/$L^2(\pi)$ Discharge]
\label{prop:ch16-effective-lipschitz-borel}
Under the stopped~\textup{(\textbf{M1})+(\textbf{M2})} setup above, $\bar{f}_{\theta_\tau}$ is $L_{\mathrm{eff}}(\tau)$-Lipschitz and satisfies
\[
  \mathcal{E}_{\mathrm{intra}}(\tau;\,\bar{f}_V^\pi) \;\le\; L_{\mathrm{eff}}(\tau)^2\,\delta_{\mathrm{val}}^2,
  \qquad
  \mathcal{E}_{\mathrm{intra}}(\tau;\,\hat{f}_V^\mu) \;\le\; L_{\mathrm{eff}}(\tau)^2\,\delta_{\mathrm{val},\mathrm{mix}}^2,
\]
with exact bias-variance split $\mathcal{E}_{\mathrm{intra}}(\tau;\,\hat{f}_V^\mu) = \mathcal{E}_{\mathrm{intra}}(\tau;\,\bar{f}_V^\pi) + \sum_{a=1}^{M_{\mathrm{val}}} \pi(V_a)\|\bar{f}_V^\pi(a) - \hat{f}_V^\mu(a)\|_2^2$. Whenever $\mathbb{E}_\pi[\|x\|_2^2] \le R_{X,\pi}^2 < \infty$ (or bounded valley radius), $L_{\mathrm{eff}}(\tau)$-Lipschitzness certifies Borel measurability and $\pi$-integrability on continuous $\mathbb{R}^d$, establishing~\eqref{eq:unseen-test-risk-pop} for both non-strict and strict margin errors.
\end{proposition}

Empirical training margins certify the empirical mean $\hat{f}_V^\mu$ rather than the population mean $\bar{f}_V^\pi$, producing the bias-variance split above (proved in Appendix~\ref{app:proofs} via conditional-mean $L^2$-optimality and Bochner--Jensen convexity, using Supporting Lemmas~\ref{prop:ch10-energy-ceiling-and-dissipation}\textup{(1)} and~\ref{thm:ch10-zero-tube-lono-discharge}\textup{(2)}). On general Borel spaces $(\mathbb{R}^d, \mathcal{B}(\mathbb{R}^d), \pi)$ with Borel valley partition $\{V_a\}$, $1$-Lipschitz centering $P_C$ and $L_{\mathrm{eff}}(\tau)$-Lipschitzness make $x \mapsto \|\bar{f}_{\theta_\tau}(x) - v_a\|_2^2$ continuous with quadratic growth on each $V_a$. Thus $\mathbb{E}_\pi[\|x\|_2^2] < \infty$ guarantees $\pi$-integrability directly, while quantitative dispersion control passes immediately to the anisotropic $2 \times 2$ filter below.

To decouple transverse ambient dispersion from coherent task variance, split $\delta_{\mathrm{val}}^2 = \delta_\parallel^2 + \delta_\perp^2$ along an orthonormal basis $Q_0$ spanning $\mathrm{col}(X_{\mathrm{val}})$ or $U_{\mathrm{low}}$. Decompose $A_\ell(\tau) = A_\ell^{\mathrm{trans}}(\tau) + U_{\mathrm{coh},\ell}(\tau) Q_{\ell-1}^\top$ with $U_{\mathrm{coh},\ell}(\tau) := (A_\ell(\tau) - A_\ell(0))Q_{\ell-1}$, shear rank $k_\ell \ge 0$, and orthonormal $Q_{\ell-1} \in \mathbb{R}^{m_{\ell-1}\times k_\ell}$, routing off-$Q_{\ell-1}$ components of $\mathcal{P}_\ell$ ($P_\ell \ge 2$) into $A_\ell^{\mathrm{trans}}(\tau)$ (Definition~\ref{def:ch14-outlier-secant-div}\textup{(2)}). Define the width-normalized stage coefficients
\begin{align*}
  \hat{c}_{\mathrm{trans},1} &\;:=\; L_\sigma m_1^{-1/2}\|A_1^{\mathrm{trans}}(\tau)\|_{\mathrm{op}}, \\
  a &\;:=\; \max_{2\le\ell\le L}\Bigl(\alpha_{\mathrm{skip},\ell} + \beta_{\mathrm{skip},\ell} L_\sigma\sqrt{\tfrac{m_{\ell-1}}{m_\ell}}\,\|A_\ell(\tau)Q_{\ell-1}\|_{\mathrm{op}}\Bigr), \\
  c_{\mathrm{trans}} &\;:=\; \max_{2\le\ell\le L}\Bigl(\alpha_{\mathrm{skip},\ell} + \beta_{\mathrm{skip},\ell} L_\sigma\sqrt{\tfrac{m_{\ell-1}}{m_\ell}}\,\|A_\ell^{\mathrm{trans}}(\tau)\|_{\mathrm{op}}\Bigr).
\end{align*}
Given $a, b, \eta_{\mathrm{c}} \ge 0$ and $0 \le c_{\mathrm{trans}} < \lambda_{\mathrm{coh}}$ with $a > c_{\mathrm{trans}}$ or $b\,\eta_{\mathrm{c}} > 0$, define $p(\lambda) := (\lambda - a)(\lambda - c_{\mathrm{trans}}) - b\,\eta_{\mathrm{c}}$ and its Perron root
\[
  \lambda_+^{\mathrm{Per}}
  \;:=\;
  \tfrac{1}{2}\Bigl(a + c_{\mathrm{trans}} + \sqrt{(a - c_{\mathrm{trans}})^2 + 4 b\,\eta_{\mathrm{c}}}\Bigr)
  \;\ge\; \max(a, c_{\mathrm{trans}}).
\]
For any rational envelope $\lambda_{\mathrm{ub}} > \max(a, c_{\mathrm{trans}})$, define the Lyapunov cone functional $\Phi_\ell^{\mathrm{ub}} := \delta_{\parallel,\ell} + \frac{\eta_{\mathrm{c}}}{\lambda_{\mathrm{ub}} - c_{\mathrm{trans}}}\,\delta_{\perp,\ell}$, specializing to $\Phi_\ell^{\mathrm{Per}}$ at $\lambda_{\mathrm{ub}} = \lambda_+^{\mathrm{Per}}$. Globally on $\mathbb{R}^d \times \mathbb{R}^d$, the secant bound $|s_{\ell,j}| \le L_\sigma$ (or $L_\sigma + \varepsilon_{\mathrm{dip}}$ for $\JMk{k_*}^{\mathrm{qm}}(\varepsilon_{\mathrm{dip}})$) defines the \emph{global worst-case filter} $M_{\mathrm{wc}} := \bigl(\begin{smallmatrix} a & c_{\mathrm{trans}} \\ b & c_{\mathrm{trans}} \end{smallmatrix}\bigr)$ ($\eta_{\mathrm{c}} = c_{\mathrm{trans}}$, root $\lambda_+^{\mathrm{wc}}$). For simplex calibration, fix $B_C \in \mathbb{R}^{C \times r_{\mathrm{task}}}$ with $B_C^\top B_C = I_{r_{\mathrm{task}}}$ and $\mathbf{1}_C^\top B_C = 0$, let $Q_{L,\mathrm{coh}}$ be orthonormal spanning $\mathrm{col}(H_{L,\mathrm{coh}}(\tau))$, and set $W_{\mathrm{out},\mathrm{coh}} := \sqrt{m_L}\,B_C^\top P_C W_{\mathrm{out}}(\tau)\,Q_{L,\mathrm{coh}}$.

Weighting transverse dispersion by the rational factor $\eta_{\mathrm{c}}/(\lambda_{\mathrm{ub}} - c_{\mathrm{trans}})$ collapses the coupled $2 \times 2$ recursion into a scalar geometric decay $\Phi_\ell^{\mathrm{ub}} \le \lambda_{\mathrm{ub}}\Phi_{\ell-1}^{\mathrm{ub}}$ in rational arithmetic. At boundary equality $p(\lambda_{\mathrm{ub}}) = 0$, $\lambda_{\mathrm{ub}}$ specializes to the Perron root $\lambda_+^{\mathrm{Per}}$, which exceeds $\max(a, c_{\mathrm{trans}})$ whenever $b\,\eta_{\mathrm{c}} > 0$.

\begin{proposition}[Width-Normalized $2 \times 2$ Anisotropic Spatial Filter]
\label{prop:ch16-wall2-eintra}
Suppose $\delta_{\perp,1} \le b_1\delta_\parallel + \hat{c}_{\mathrm{trans},1}\delta_\perp$ and $(\delta_{\parallel,\ell}, \delta_{\perp,\ell})^\top \le \bigl(\begin{smallmatrix} a & \eta_{\mathrm{c}} \\ b & c_{\mathrm{trans}} \end{smallmatrix}\bigr)(\delta_{\parallel,\ell-1}, \delta_{\perp,\ell-1})^\top$ for $2 \le \ell \le L$, with $0 \le c_{\mathrm{trans}} < \lambda_{\mathrm{coh}}$ and $a > c_{\mathrm{trans}}$ or $b\,\eta_{\mathrm{c}} > 0$. Then:
\begin{enumerate}[label=\textup{(\arabic*)},leftmargin=2.2em,itemsep=2pt]
  \item \emph{Rational Lyapunov cone:} For any $\lambda_{\mathrm{ub}} > \max(a, c_{\mathrm{trans}})$ with $p(\lambda_{\mathrm{ub}}) \ge 0$ and all $L \ge 2$, $\Phi_\ell^{\mathrm{ub}} \le \lambda_{\mathrm{ub}}\Phi_{\ell-1}^{\mathrm{ub}}$, $\Phi_L^{\mathrm{ub}} \le \lambda_{\mathrm{ub}}^{L-1}\Phi_1^{\mathrm{ub}}$, and
  \begin{align*}
    \delta_{\parallel,L}^2 + \delta_{\perp,L}^2
    &\;\le\; 4 c_{\mathrm{trans}}^{2(L-1)}\bigl(b_1^2\delta_\parallel^2 + \hat{c}_{\mathrm{trans},1}^2\delta_\perp^2\bigr)
      + 4\Bigl(1 + \frac{b^2}{(\lambda_{\mathrm{ub}} - c_{\mathrm{trans}})^2}\Bigr)\lambda_{\mathrm{ub}}^{2(L-1)} \\
    &\qquad\qquad \times \Bigl(\delta_{\parallel,1}^2 + \frac{2\eta_{\mathrm{c}}^2}{(\lambda_{\mathrm{ub}} - c_{\mathrm{trans}})^2}\bigl(b_1^2\delta_\parallel^2 + \hat{c}_{\mathrm{trans},1}^2\delta_\perp^2\bigr)\Bigr).
  \end{align*}
  \item \emph{Simplex-calibrated normalization:} Under $\gamma_{\mathrm{tr}} \ge c_{\mathrm{sig}}\sigma_{\min}(W_{\mathrm{out},\mathrm{coh}})\lambda_{\mathrm{coh}}^L$, dividing by $\lambda_{\mathrm{coh}}^{2L}$ cancels readout norms identically:
  \[
    c_{\mathrm{trans}}^{2(L-1)} \;\longmapsto\; \lambda_{\mathrm{coh}}^{-2}(c_{\mathrm{trans}}/\lambda_{\mathrm{coh}})^{2(L-1)},
    \qquad
    \lambda_{\mathrm{ub}}^{2(L-1)} \;\longmapsto\; \lambda_{\mathrm{coh}}^{-2}(\lambda_{\mathrm{ub}}/\lambda_{\mathrm{coh}})^{2(L-1)},
  \]
  and likewise with $\lambda_+^{\mathrm{Per}}$ in place of $\lambda_{\mathrm{ub}}$.
  \item \emph{Perron ceiling equivalence:} For any ceiling $\lambda_{\mathrm{ub}} > \max(a, c_{\mathrm{trans}})$,
  \begin{equation}
    \lambda_+^{\mathrm{Per}} \;<\; \lambda_{\mathrm{ub}}
    \;\Longleftrightarrow\;
    p(\lambda_{\mathrm{ub}}) \;>\; 0
    \;\Longleftrightarrow\;
    b\,\eta_{\mathrm{c}} \;<\; (\lambda_{\mathrm{ub}} - a)(\lambda_{\mathrm{ub}} - c_{\mathrm{trans}}).
    \label{eq:ch16-perron-equiv}
  \end{equation}
\end{enumerate}
\end{proposition}

At boundary equality $b\,\eta_{\mathrm{c}} = (\lambda_+^{\mathrm{Per}} - a)(\lambda_+^{\mathrm{Per}} - c_{\mathrm{trans}})$, part~\textup{(1)} holds at $\lambda_{\mathrm{ub}} = \lambda_+^{\mathrm{Per}}$. Strict geometric transverse contraction at rate $(c_{\mathrm{trans}}/\lambda_{\mathrm{coh}})^{2(L-1)} < 1$ requires only $0 \le c_{\mathrm{trans}} < \lambda_{\mathrm{coh}}$. On plain stacks sharing uniform per-layer operator bounds, submultiplicativity enforces $\lambda_{\mathrm{coh}} \le a \le \lambda_+^{\mathrm{Per}}$, so the ratio $(\lambda_+^{\mathrm{Per}}/\lambda_{\mathrm{coh}})^{2(L-1)} \ge 1$ is bounded across finite depth $2 \le L \le L_{\max}$ by small cross-leakage $\eta_{\mathrm{c}}^2$ (while strict $\lambda_+^{\mathrm{Per}} < \lambda_{\mathrm{coh}}$ arises on residual skip branches with $\alpha_{\mathrm{skip},\ell} > 0$). In the pure-transverse specialization $\eta_{\mathrm{c}} = b_1 = 0$, the bound simplifies to $2\lambda_{\mathrm{coh}}^{-2}\hat{c}_{\mathrm{trans},1}^2(c_{\mathrm{trans}}/\lambda_{\mathrm{coh}})^{2(L-1)}\delta_\perp^2 + 2 C_\parallel(\tau)\delta_\parallel^2$ (cf.\ Proposition~\ref{prop:ch15-spatial-snr-converse}\textup{(1)}), scaled at readout by $\kappa_{\mathrm{out}}^2 := m_L\|P_C W_{\mathrm{out}}(\tau)\|_{\mathrm{op}}^2/\sigma_{\min}(W_{\mathrm{out},\mathrm{coh}})^2$ (Appendix~\ref{app:proofs}).

\begin{definition}[Anisotropic Logit/CE Dispersion Floor]
\label{def:ch16-anisotropic-floor}
With $\widetilde{W}_{\mathrm{out}} := m_L^{1/2} W_{\mathrm{out}}$ and $V_{\mathrm{feat}}^{\mathrm{II}} \le \frac{1}{4}\mu_{\mathrm{aug}}$ matching~\eqref{eq:v-feat-ii-cap}, define the \emph{anisotropic logit/CE dispersion floor} at stopping time $\tau$ by
\[
  \varepsilon_{\mathrm{floor}}^{\mathrm{aniso}}(\tau)
  \;:=\;
  \max\!\Biggl(
    8\Lambda_W^{\mathrm{II}}\sqrt{V_{\mathrm{feat}}^{\mathrm{II}}},\;\;
    3\,\|\widetilde{W}_{\mathrm{out}}(\tau)\|_{\mathrm{op}}^2\Bigl(1 + \frac{K_{\max}}{\lambda_{\mathrm{tr}}}\Bigr)
    \frac{\mathcal{E}_{\mu,W}(\tilde{h}_L(\cdot;\tau))}{m_L\,\lambda_{\mathrm{tr}}}
  \Biggr).
\]
\end{definition}

Proposition~\ref{prop:ch16-wall2-eintra} treats the stopped stage envelopes $(a, b, c_{\mathrm{trans}}, \eta_{\mathrm{c}})$ as given; to close generalization from initialization without step-quantified assumptions, we next discharge those filter constants directly from $t = 0$ on $\Omega_{\mathrm{good}}$ under the Balanced Ratchet Scale Regime (Definition~\ref{def:ch15-balanced-ratchet-regime}, Lemma~\ref{lem:ch15-three-way-split-budget}\textup{(1)}, and Theorem~\ref{thm:ch10-autonomous-m2-cesgd}, holding with probability $\ge 1 - \delta_{\mathrm{init}}$). Set $B_{\mathrm{res},\max} := \max_{2\le\ell\le L} B_{\mathrm{res},\ell}^{\mathrm{I}} + B_{\mathrm{hid},2}^{\mathrm{II}}$, $c_{\mathrm{trans},0} := 4\sigma_{\mathrm{hid}} L_\sigma \le \frac{1}{2}$, and $\bar{G}_{L,\mathrm{coh}} := m_L^{-1} H_{L,\mathrm{coh}}^\top H_{L,\mathrm{coh}}$. For $\sigma \in \JMk{k_*}^{\mathrm{qm}}(\varepsilon_{\mathrm{dip}})$ with anchor $\bar{s}_{\mathrm{anchor}} \in [-\varepsilon_{\mathrm{dip}}, L_\sigma]$ and secant $s_\sigma(z, z') := (\sigma(z) - \sigma(z'))/(z - z')$ for $z \neq z'$ ($s_\sigma(z, z) := \bar{s}_{\mathrm{anchor}}$), let $\varepsilon_{\mathrm{sec},U} \ge 0$ satisfy
\[
  |s_\sigma(z, z') - \bar{s}_{\mathrm{anchor}}|
  \;\le\;
  \varepsilon_{\mathrm{sec},U} \qquad (\forall\, z, z' \in [z_2 - r_{\mathrm{act}},\, z_2 + r_{\mathrm{act}}]).
\]
Define the pointwise outlier set $S_\ell^{\mathrm{pt}}(x) := \{j \in [m_\ell] : |z_{\ell,j}(x;\tau_{\mathrm{ep}}) - z_2| > r_{\mathrm{act}}\}$ and the pointwise bulk event $E_{\mathrm{bulk}}^{\mathrm{pt}} := \{x \in \mathbb{R}^d : \forall\,\ell \in [L],\; |S_\ell^{\mathrm{pt}}(x)| \le \frac{1}{2}\rho_{\mathrm{out}}^{\mathrm{pt}} m_\ell\}$. Under frame incoherence $\max_j\|Q_\ell^\top e_j\|_2 \le \mu_Q/\sqrt{m_\ell}$, set $\kappa_{\mathrm{sec}} := 4\sigma_{\mathrm{hid}}\mu_Q$ and
\[
  \eta_{\mathrm{c},0}
  \;:=\;
  (L_\sigma + \varepsilon_{\mathrm{dip}})\bigl(B_{\mathrm{res},\max} + \kappa_{\mathrm{sec}}\sqrt{\rho_{\mathrm{out}}^{\mathrm{pt}}}\bigr)
  + 4\sigma_{\mathrm{hid}}\varepsilon_{\mathrm{sec},U}.
\]

\begin{proposition}[Deterministic $t = 0$ Perron Discharge on $\Omega_{\mathrm{good}}$]
\label{prop:ch16-t0-perron-discharge}
Under the Balanced Ratchet Scale Regime on $\Omega_{\mathrm{good}}$, at stopping time $\tau_{\mathrm{ep}}$:
\begin{enumerate}[label=\textup{(\arabic*)},leftmargin=2.2em,itemsep=2pt]
  \item \emph{Transverse envelope:} Uniform-width bare plain stacks obey $c_{\mathrm{trans}} \le c_{\mathrm{trans},0} + L_\sigma B_{\mathrm{res},\max}$.
  \item \emph{Coherent gain floor:} From $\bar{G}_{L,\mathrm{coh}}(E_1) \succeq \mu_{\mathrm{act}} I_{r_{\mathrm{task}}}$ and $\bar{G}_{L,\mathrm{coh}}(\tau_{\mathrm{ep}}) \succeq \frac{9}{16}\mu_{\mathrm{act}} I_{r_{\mathrm{task}}}$, one obtains $\lambda_{\mathrm{coh}} \ge \lambda_{\mathrm{coh},0} := (\frac{3}{4}\sqrt{\mu_{\mathrm{act}}})^{1/L}$.
  \item \emph{Active-window cross-leakage:} On bare uncentered plain stacks ($2 \le \ell \le L$, $S_\ell^{\mathrm{fix}} = 0$, $\alpha_{\mathrm{skip},\ell} = 0$, $\beta_{\mathrm{skip},\ell} = 1$), $Q_\ell^\top A_\ell(0) P_{Q_{\ell-1}^\perp} = 0$ and $E_{\mathrm{bulk}}^{\mathrm{pt}} \times E_{\mathrm{bulk}}^{\mathrm{pt}}$ pairs obey $\eta_{\mathrm{c}} \le \eta_{\mathrm{c},0}$.
\end{enumerate}
Hence, for any $\lambda_{\mathrm{ub}} > \max(a, c_{\mathrm{trans},0} + L_\sigma B_{\mathrm{res},\max})$,
\begin{equation}
  b\,\eta_{\mathrm{c},0} \;<\; (\lambda_{\mathrm{ub}} - a)(\lambda_{\mathrm{ub}} - c_{\mathrm{trans},0} - L_\sigma B_{\mathrm{res},\max})
  \label{eq:ch16-t0-perron-discharge}
\end{equation}
discharges $\lambda_+^{\mathrm{Per}} < \lambda_{\mathrm{ub}}$ deterministically on $\Omega_{\mathrm{good}}$.
\end{proposition}

Whenever $\lambda_{\mathrm{coh},0} > c_{\mathrm{trans},0} + L_\sigma B_{\mathrm{res},\max}$, parts~\textup{(1)--(2)} certify $c_{\mathrm{trans}} < \lambda_{\mathrm{coh}}$ directly. Bounding Phase-II empirical feature variance $V_{\mathrm{feat}}^{\mathrm{II}}$ across the Phase-II stopping region uses the global filter $M_{\mathrm{wc}}$ ($\eta_{\mathrm{c}} = c_{\mathrm{trans}}$ on $\mathbb{R}^d \times \mathbb{R}^d$, Section~\ref{sec:ratchet-autonomous-structural}), keeping $V_{\mathrm{feat}}^{\mathrm{II}}$ immune to single-sample outliers. On $E_{\mathrm{bulk}}^{\mathrm{pt}} \times E_{\mathrm{bulk}}^{\mathrm{pt}}$, $\eta_{\mathrm{c},0}$ sharpens via $Q_\ell^\top A_\ell(0) P_{Q_{\ell-1}^\perp} = 0$, with $\varepsilon_{\mathrm{sec},U} = 0$ whenever $\sigma$ is affine on $[z_2 - r_{\mathrm{act}}, z_2 + r_{\mathrm{act}}]$ and explicit $\Omega_{\mathrm{good}}$ active-bulk frame-coherence envelopes at $\rho_{\mathrm{out}}^{\mathrm{pt}} = \rho_{\mathrm{out}}$ recorded in Appendix~\ref{app:proofs}. General skip branches or unequal aspect ratios replace the transverse envelope by $\max_{2\le\ell\le L}\bigl(\alpha_{\mathrm{skip},\ell} + \beta_{\mathrm{skip},\ell}\sqrt{m_{\ell-1}/m_\ell}(c_{\mathrm{trans},0} + L_\sigma B_{\mathrm{res},\max})\bigr)$ and evaluate under $M_{\mathrm{wc}}$ unless an explicit skip-pullback identity holds.

Finally, we cancel the readout norm identically via a $0$-homogeneous signal-to-noise bridge. Factor the centered readout as $P_C W_{\mathrm{out}}(\tau) = B_C V_{\mathrm{out}}^\top$, where $B_C \in \mathbb{R}^{C \times r_{\mathrm{task}}}$ satisfies $\mathbf{1}_C^\top B_C = 0$ and $B_C^\top B_C \succeq c_{\mathrm{head}}\|B_C\|_F^2 I_{r_{\mathrm{task}}}$ ($c_{\mathrm{head}} > 0$), while $V_{\mathrm{out}}, H_{L,\mathrm{coh}}(\tau) \in \mathbb{R}^{m_L \times r_{\mathrm{task}}}$ have full column rank with $\det(V_{\mathrm{out}}^\top H_{L,\mathrm{coh}}(\tau)) \neq 0$. Set $\mathcal{E}_{\mathrm{intra}}^{\mathrm{feat}}(\tau) := \mathbb{E}_{x\sim\pi}[\|\tilde{h}_L(x) - \bar{h}_V(V(x))\|_2^2]$, $G_{L,\mathrm{coh}}(\tau) := H_{L,\mathrm{coh}}(\tau)^\top H_{L,\mathrm{coh}}(\tau) = m_L\bar{G}_{L,\mathrm{coh}}(\tau)$, and
\[
  \mathrm{SNR}_T^{-1} \;:=\; \frac{\mathcal{E}_{\mathrm{intra}}^{\mathrm{feat}}(\tau)}{\tr G_{L,\mathrm{coh}}(\tau)},
  \qquad
  \rho_{\mathrm{align},VH}(\tau)
  \;:=\;
  \frac{(\det(V_{\mathrm{out}}^\top H_{L,\mathrm{coh}}(\tau)))^2}{\det(V_{\mathrm{out}}^\top V_{\mathrm{out}})\det G_{L,\mathrm{coh}}(\tau)}
  \;\in\; (0, 1],
\]
together with Loewner Gram brackets
\[
  \mu_V I_{r_{\mathrm{task}}} \;\preceq\; V_{\mathrm{out}}^\top V_{\mathrm{out}} \;\preceq\; \Lambda_V I_{r_{\mathrm{task}}},
  \qquad
  \mu_H I_{r_{\mathrm{task}}} \;\preceq\; G_{L,\mathrm{coh}}(\tau) \;\preceq\; \Lambda_H I_{r_{\mathrm{task}}}
\]
($0 < \mu_V \le \Lambda_V$, $0 < \mu_H \le \Lambda_H$) and Loewner condition ratios $\kappa_V^2 := \Lambda_V / \mu_V \ge 1$ and $\kappa_H^2 := \Lambda_H / \mu_H \ge 1$.

\begin{proposition}[Readout Cauchy--Schwarz and $0$-Homogeneous $\mathrm{SNR}_T^{-1}$ Bridge]
\label{prop:ch16-snr-bridge}
Retain the readout factorization above. Assume $\gamma_{\mathrm{tr}} > \gamma_{\mathrm{test}}$, $c_{\mathrm{marg}}\|P_C W_{\mathrm{out}}(\tau) H_{L,\mathrm{coh}}(\tau)\|_F^2 \le (\gamma_{\mathrm{tr}} - \gamma_{\mathrm{test}})^2$ ($c_{\mathrm{marg}} > 0$), and $\Delta_{\mathrm{val}} := \theta_{\mathrm{split}}(\gamma_{\mathrm{tr}} - \gamma_{\mathrm{test}})$ with $\theta_{\mathrm{split}} \in (0, 1]$ ($\theta_{\mathrm{split}} = 1$ at $M_{\mathrm{val}} = C$). Then
\[
  \frac{2}{\Delta_{\mathrm{val}}^2}\,\mathcal{E}_{\mathrm{intra}}(\tau)
  \;\le\;
  \frac{2}{\theta_{\mathrm{split}}^2\,\rho_{\mathrm{align}}^{\mathrm{eff}}(\tau)}\,\mathrm{SNR}_T^{-1},
  \qquad
  \rho_{\mathrm{align}}^{\mathrm{eff}}(\tau)
  \;:=\;
  \frac{c_{\mathrm{marg}}\,c_{\mathrm{head}}\,\rho_{\mathrm{align},VH}(\tau)}{\min(\kappa_V^2,\,\kappa_H^2)} \;>\; 0,
\]
cancelling $\|P_C W_{\mathrm{out}}(\tau)\|_F^2$ identically in~\eqref{eq:unseen-test-risk-pop}. Moreover, if the rows of $P_C W_{\mathrm{out}}(0)$ and all $\tilde{h}_L(x_s; t)$ ($t < \tau$) lie in $\mathrm{col}(H_{L,\mathrm{coh}}(\tau))$, Bregman nullspace invariance allows $V_{\mathrm{out}} := H_{L,\mathrm{coh}}(\tau)$ and $B_C := P_C W_{\mathrm{out}}(\tau) H_{L,\mathrm{coh}}(\tau) G_{L,\mathrm{coh}}(\tau)^{-1}$, discharging $\rho_{\mathrm{align},VH}(\tau) = 1$ automatically.
\end{proposition}

Both the valley margin $\gamma_{\mathrm{tr}}$ and the intra-valley logit spread scale linearly with $\|P_C W_{\mathrm{out}}(\tau)\|_F$, so their squared ratio cancels the readout norm completely into $\mathrm{SNR}_T^{-1}$. Zero-centered readout initialization $P_C W_{\mathrm{out}}(0) = 0$ (distinct from Theorem~\ref{thm:hinge-fa-bn}'s non-zero Rademacher readout ensemble) keeps all readout rows inside $\mathrm{col}(H_{L,\mathrm{coh}}(\tau))$ whenever historical features remain in that subspace, giving $\rho_{\mathrm{align},VH}(\tau) = 1$. Appendix~\ref{app:proofs} proves Proposition~\ref{prop:ch16-snr-bridge} in ordered-field arithmetic via Sequential Schur Heights (Definition~\ref{def:ch10-sequential-schur}), preserving invariance under global logit rescalings $(\bar{f}, \gamma_{\mathrm{tr}}, \gamma_{\mathrm{test}}) \mapsto (\alpha\bar{f}, \alpha\gamma_{\mathrm{tr}}, \alpha\gamma_{\mathrm{test}})$ ($\alpha > 0$) and layerwise Dinh rescalings $(\tilde{h}_L, W_{\mathrm{out}}) \mapsto (\lambda\tilde{h}_L, \lambda^{-1}W_{\mathrm{out}})$.

\subsubsection{End-to-End Ratchet Enclosure Generalization}

We now compose epoch-partition CE-SGD arrival (Theorem~\ref{thm:ch10-autonomous-m2-cesgd}) and dynamical multimodal power folding (Theorems~\ref{thm:ch15-unfrozen-euler-ratchet}--\ref{thm:ch15-multimodal-power-folding}) with Propositions~\ref{prop:ch16-effective-lipschitz-borel}--\ref{prop:ch16-snr-bridge} and Theorem~\ref{thm:ch10-unseen-test-generalization}.

\paragraph{Architecture and activation setup.}
Fix $k \ge 0$ with plain-stack depth $2 \le L = k + 2 \le L_{\max}$, $C \ge 2$ classes, and $\sigma \in \JMk{k_*}^{\mathrm{qm}}(\varepsilon_{\mathrm{dip}})$ ($0 \le \varepsilon_{\mathrm{dip}} < w_{\min}$; Definition~\ref{def:intro-jet-mother} and Proposition~\ref{rem:ch7-forward-diff-witnesses}), covering monotone $\JMk{2}$/$\JMk{3}$ and curved quasi-monotone $\JMk{3}^{\mathrm{qm}}$ wavelets. Take widths $m_\ell \ge m_*(k, r_{\mathrm{task}}, \delta_{\mathrm{init}})$ and Balanced Ratchet Scale Regime scales (Definition~\ref{def:ch15-balanced-ratchet-regime}, Appendix~\ref{app:proofs}).

\paragraph{Population law, macro-valleys, and sample threshold.}
Let $\pi$ be a Borel probability measure on $\mathbb{R}^d$ with canonical class-fiber partition $\{V_c\}_{c=1}^C$ ($M_{\mathrm{val}} = C$, $\pi_{\mathrm{val}}(c) := \pi(V_c) \ge \pi_{\min,\pi} > 0$, $\pi_c := \pi(\cdot \mid y = c)$). Let $U_{\mathrm{low}} \supseteq U_{\mathrm{task}}(\pi) := \mathrm{col}(X_{\mathrm{val}}(\pi))$ satisfy $\sigma_{\min}(X_{\mathrm{val}}(\pi)) > 0$, decomposing $x = x_\parallel + x_\perp$ with class means $\mu_{\parallel,c}, \mu_{\perp,c}$; zero-centroid tasks ($X_{\mathrm{val}}(\pi) = 0$, $\Delta\Sigma_{\mathrm{val}}(\pi) \neq 0$) enter through Layer-$1$ feature contrast $\hat{H}_{1,\mathrm{val}}$ in Corollary~\ref{cor:ch16-multimodal-folding-enclosure} below. Assume finite second moments $\mathbb{E}_\pi[\|x\|_2^2] \le R_{X,\pi}^2$ (setting $R_X^2 := \frac{10}{\delta_{\mathrm{data}}} R_{X,\pi}^2$), $\sigma_{\parallel,\pi}^2$, and $\sigma_{\perp,\pi}^2$, and a kernel $0 \le K \le K_{\max}$ with $\kappa_{\mathrm{cov},c,\pi}, \lambda_{\mathrm{pop},c} > 0$. Fix $\delta_{\mathrm{init}}, \delta_{\mathrm{data}} \in (0, 1)$, target $\varepsilon_{\mathrm{goal}} \in (\varepsilon_{\mathrm{floor},\mathrm{pop}}^{\mathrm{aniso}}, \pi_{\min,\pi}/8)$, and $\gamma_{\mathrm{test}} < \gamma_{\mathrm{tr}}^{\mathrm{bulk}} := \log(\pi_{\min,\pi}/(8\varepsilon_{\mathrm{goal}}))$, where $\varepsilon_{\mathrm{floor},\mathrm{pop}}^{\mathrm{aniso}}$ is the population counterpart of Definition~\ref{def:ch16-anisotropic-floor} with $V_{\mathrm{feat}}^{\mathrm{II}} \le \frac{1}{4}\mu_{\mathrm{aug}}$ matching~\eqref{eq:v-feat-ii-cap}. Assume $\mathcal{E}_{\mu_{\omega_{\mathrm{data}}},W}(x)/\lambda_{\mathrm{tr}} \le \varepsilon_{\mathrm{disp}}^{\mathrm{I}}$ (certified whenever $\frac{10 K_{\max}}{\delta_{\mathrm{data}}}(\sigma_{\parallel,\pi}^2 + \sigma_{\perp,\pi}^2) \le \lambda_{\mathrm{tr}}\varepsilon_{\mathrm{disp}}^{\mathrm{I}}$), and define the \emph{macro-valley sample threshold}
\begin{equation}
  N_{\min}^{\mathrm{macro}}
  \;:=\;
  \max\!\Biggl(
    \Bigl\lceil\frac{12}{\pi_{\min,\pi}}\log\!\Bigl(\frac{4 C}{\delta_{\mathrm{data}}}\Bigr)\Bigr\rceil,\;\;
    \Bigl\lceil\frac{250\,\sigma_{\parallel,\pi}^2}{\pi_{\min,\pi}\,\delta_{\mathrm{data}}\,\sigma_{\min}(X_{\mathrm{val}}(\pi))^2}\Bigr\rceil
  \Biggr).
  \label{eq:ch16-nmin-macro}
\end{equation}
If $U_{\mathrm{task}}(\pi) \not\subseteq U_{\mathrm{low}}$, replace $\sigma_{\parallel,\pi}^2$ by $\sigma_{\parallel,\pi}^2 + \sigma_{\perp,\pi}^2$ in~\eqref{eq:ch16-nmin-macro}. On static sub-class macro-valley partitions ($M_{\mathrm{val}} > C$), replace $C$ by $M_{\mathrm{val}}$ and $\pi_{\min,\pi}$ by $\pi_{\min,\mathrm{val}} := \min_{a \in [M_{\mathrm{val}}]}\pi(V_a) > 0$.

Set $E_{\mathrm{bulk},c}^{\mathrm{pt}} := V_c \cap E_{\mathrm{bulk}}^{\mathrm{pt}}$, conditional empirical bulk mean $\hat{f}_{V_c}^{\mu,\mathrm{bulk}} := \mathbb{E}_{\mu_{\omega_{\mathrm{data}},c}(\cdot \mid E_{\mathrm{bulk},c}^{\mathrm{pt}})}[\bar{f}_{\theta_{\tau_{\mathrm{ep}}}}]$ whenever $\mu_{\omega_{\mathrm{data}},c}(E_{\mathrm{bulk},c}^{\mathrm{pt}}) > 0$, mixed dispersions $\delta_{\parallel,\mathrm{mix}}^2 := (1 + \frac{40}{\delta_{\mathrm{data}}})\sigma_{\parallel,\pi}^2$ and $\delta_{\perp,\mathrm{mix}}^2 := (1 + \frac{40}{\delta_{\mathrm{data}}})\sigma_{\perp,\pi}^2$, and bulk intra-valley dispersion
\[
  \mathcal{E}_{\mathrm{intra}}^{\mathrm{bulk}}(\tau_{\mathrm{ep}})
  \;:=\;
  \sum_{c=1}^C \pi_{\mathrm{val}}(c)\,\mathbb{E}_{x\sim\pi_c}\!\Bigl[\mathbf{1}_{E_{\mathrm{bulk},c}^{\mathrm{pt}}}(x)\,\|\bar{f}_{\theta_{\tau_{\mathrm{ep}}}}(x) - \hat{f}_{V_c}^{\mu,\mathrm{bulk}}\|_2^2\Bigr].
\]
Write $N_c := N\mu_{\omega_{\mathrm{data}}}(V_c)$, let $E \in \mathbb{R}^{d \times C}$ have columns $E_{:,c} := \mathbf{1}_{N_c \ge 1}\sqrt{\mu_{\omega_{\mathrm{data}}}(V_c)}\,(\hat{x}_c^\mu - \bar{x}_c^\pi)$ so $\|E\|_F^2 = \sum_{c=1}^C \mathbf{1}_{N_c \ge 1}\allowbreak\mu_{\omega_{\mathrm{data}}}(V_c)\allowbreak\|\hat{x}_c^\mu - \bar{x}_c^\pi\|_2^2$, and set $B_{z,\ell,\nu}^2 := m_\ell^{-1}\mathbb{E}_{x\sim\nu}[\|z_\ell(x;\tau_{\mathrm{ep}}) - z_2\mathbf{1}\|_2^2]$ for $\nu \in \{\pi, \mu_{\omega_{\mathrm{data}}}\}$.

\begin{lemma}[Finite-$N$ Class-Fiber and Macro-Valley Sampling Certificate]
\label{lem:ch16-macro-valley-sample-cert}
Under the population setup above, whenever $N \ge N_{\min}^{\mathrm{macro}}$ and $\omega_{\mathrm{data}} \sim \pi^{\otimes N}$, Events~\textup{(E1)--(E6)} of Appendix~\ref{app:proofs} hold jointly with probability at least $1 - \delta_{\mathrm{data}}$. On this event, for all $c \in [C]$,
\[
  \mu_{\omega_{\mathrm{data}}}(V_c) \in \bigl[\tfrac{1}{2}, \tfrac{3}{2}\bigr]\pi_{\mathrm{val}}(c),
  \qquad
  \frac{1}{N}\sum_{s=1}^N \|x_s\|_2^2 \le R_X^2,
  \qquad
  \sigma_{\min}\bigl(X_{\mathrm{val}}(\mu_{\omega_{\mathrm{data}}})\bigr) \ge \frac{1}{2}\sigma_{\min}\bigl(X_{\mathrm{val}}(\pi)\bigr),
\]
$\|E\|_F^2 \le \frac{10(\sigma_{\parallel,\pi}^2 + \sigma_{\perp,\pi}^2)}{\pi_{\min,\pi}\delta_{\mathrm{data}} N}$, and the empirical orthogonal spreads are at most $\frac{10}{\delta_{\mathrm{data}}}\sigma_{\parallel,\pi}^2$ and $\frac{10}{\delta_{\mathrm{data}}}\sigma_{\perp,\pi}^2$, certifying hypotheses~\textup{(i)--(iii)} of Theorem~\ref{thm:ch10-autonomous-m2-cesgd}.
\end{lemma}

For continuous unbounded laws $\pi$, we also control the probability that an unseen test point falls outside the active pre-activation window $E_{\mathrm{bulk}}^{\mathrm{pt}}$ using only finite second moments $R_{X,\pi}^2 < \infty$:

\begin{lemma}[Pure $L^2(\pi)$-Markov Bulk-Tail Closure]
\label{lem:ch16-l2-markov-bulk-tail}
Suppose $R_{X,\pi}^2 := \mathbb{E}_{x\sim\pi}[\|x\|_2^2] < \infty$ and $\theta_{\tau_{\mathrm{ep}}} \in \mathcal{B}_{\mathrm{II}}$ obeys the deterministic Phase-II stopping-ball envelopes $\|\tilde{A}_j(\tau_{\mathrm{ep}})\|_{\mathrm{op}} \le \Lambda_j^{\mathrm{II}}$ and $\|\tilde{b}_j(\tau_{\mathrm{ep}})\|_2 \le B_{b,j}^{\mathrm{II}}$ for all $j \in [L]$ (using $\|\cdot\|_F$ at $j = 1$).
Then there exist explicit finite Minkowski envelopes $\overline{B}_{z,\ell}^{\mathrm{II}}(R) < \infty$ (given in Appendix~\ref{app:proofs}, alongside the sharper~\textup{(\textbf{H-DC2})} centered recursion cancelling $z_2$) such that $B_{z,\ell,\pi}^2 \le \overline{B}_{z,\ell}^{\mathrm{II}}(R_{X,\pi})^2 < \infty$ for all $\ell \in [L]$, and the pointwise bulk-tail probability obeys
\[
  \mathbb{P}_{x\sim\pi}\bigl((E_{\mathrm{bulk}}^{\mathrm{pt}})^c\bigr)
  \;\le\;
  \sum_{\ell=1}^{L} \frac{2}{\rho_{\mathrm{out}}^{\mathrm{pt}}\, r_{\mathrm{act}}^2}\, B_{z,\ell,\pi}^2
  \;\le\;
  \sum_{\ell=1}^{L} \frac{2}{\rho_{\mathrm{out}}^{\mathrm{pt}}\, r_{\mathrm{act}}^2}\, \overline{B}_{z,\ell}^{\mathrm{II}}(R_{X,\pi})^2.
\]
Likewise, on Event~\textup{(E2)} ($\frac{1}{N}\sum_{s=1}^N \|x_s\|_2^2 \le R_X^2$) and $\mu_{\omega_{\mathrm{data}}}(V_c) \ge \frac{1}{2}\pi_{\mathrm{val}}(c)$, one has $B_{z,\ell,\mu}^2 \le \overline{B}_{z,\ell}^{\mathrm{II}}(R_X)^2$ and
\[
  \mu_{\omega_{\mathrm{data}},c}\bigl((E_{\mathrm{bulk},c}^{\mathrm{pt}})^c\bigr)
  \;\le\;
  \frac{4}{\pi_{\min,\pi}\,\rho_{\mathrm{out}}^{\mathrm{pt}}\,r_{\mathrm{act}}^2}
  \sum_{\ell=1}^{L} \overline{B}_{z,\ell}^{\mathrm{II}}(R_X)^2.
\]
In particular, whenever $\overline{B}_{z,\ell}^{\mathrm{II}}(R_{X,\pi}), \overline{B}_{z,\ell}^{\mathrm{II}}(R_X) \le \varepsilon_z r_{\mathrm{act}}\sqrt{\pi_{\min}\rho_{\mathrm{out}}}$ and $\rho_{\mathrm{out}}^{\mathrm{pt}} = \rho_{\mathrm{out}}$, these reduce directly to $\mathbb{P}_{x\sim\pi}((E_{\mathrm{bulk}}^{\mathrm{pt}})^c) \le 2 L \varepsilon_z^2 \pi_{\min}$ and $\mu_{\omega_{\mathrm{data}},c}((E_{\mathrm{bulk},c}^{\mathrm{pt}})^c) \le \frac{4L}{\pi_{\min,\pi}}\varepsilon_z^2\pi_{\min}$.
\end{lemma}

\begin{corollary}[End-to-End Ratchet Enclosure Generalization]
\label{cor:ch16-end-to-end-ratchet}
Under the architecture, population, and target setup above with $N \ge N_{\min}^{\mathrm{macro}}$, draw $(\omega_{\mathrm{data}}, \omega_{\mathrm{init}}) \sim \pi^{\otimes N} \times \Omega_{\mathrm{rad}}$. Then, with probability at least $1 - \delta_{\mathrm{init}} - \delta_{\mathrm{data}}$:
\begin{enumerate}[label=\textup{(\arabic*)},leftmargin=2.2em,itemsep=2pt]
  \item \emph{Joint certification:} The sampling certificate of Lemma~\ref{lem:ch16-macro-valley-sample-cert} holds jointly with $\theta_0(\omega_{\mathrm{init}}) \in \Omega_{\mathrm{good}}$, discharging hypotheses~\textup{(i)--(iii)} of Theorem~\ref{thm:ch10-autonomous-m2-cesgd}.
  \item \emph{Arrival and bulk margin:} Epoch-partition CE-SGD reaches $\mathcal{L}_{\mathrm{CE}}(\theta_{\tau_{\mathrm{ep}}}) \le \varepsilon_{\mathrm{goal}}$ with drifts $\le B_{\mathrm{hid},2}^{\mathrm{II}}, B_{\mathrm{out},2}^{\mathrm{log}}$, and $\gamma_{\mathrm{margin}}(\hat{f}_{V_c}^{\mu,\mathrm{bulk}}, c) \ge \gamma_{\mathrm{tr}}^{\mathrm{bulk}} > 0$ whenever $\mu_{\omega_{\mathrm{data}},c}(E_{\mathrm{bulk},c}^{\mathrm{pt}}) \ge \frac{1}{2}$.
  \item \emph{Unseen test-risk enclosure:} On an independent test draw $\nu_{\omega'} \sim \pi^{\otimes N'}$,
  \begin{align*}
    \mathbb{E}_{\omega'}\!\bigl[\widehat{\mathcal{R}}_{\gamma_{\mathrm{test}}}(f_{\theta_{\tau_{\mathrm{ep}}}}, \nu_{\omega'})\bigr]
    &\;=\; \mathcal{R}_{\pi, \gamma_{\mathrm{test}}}(f_{\theta_{\tau_{\mathrm{ep}}}}) \\
    &\;\le\; \mathbb{P}_{x\sim\pi}\bigl((E_{\mathrm{bulk}}^{\mathrm{pt}})^c\bigr)
      + 2\sum_{c=1}^C \pi_{\mathrm{val}}(c)\,\mu_{\omega_{\mathrm{data}},c}\bigl((E_{\mathrm{bulk},c}^{\mathrm{pt}})^c\bigr) \\
    &\qquad + \frac{2}{(\gamma_{\mathrm{tr}}^{\mathrm{bulk}} - \gamma_{\mathrm{test}})^2}\,\mathcal{E}_{\mathrm{intra}}^{\mathrm{bulk}}(\tau_{\mathrm{ep}}).
  \end{align*}
\end{enumerate}
\end{corollary}

In Corollary~\ref{cor:ch16-end-to-end-ratchet}\textup{(3)}, both tail terms vanish under $M_{\mathrm{wc}}$ and obey Lemma~\ref{lem:ch16-l2-markov-bulk-tail} on local active windows, while $\mathcal{E}_{\mathrm{intra}}^{\mathrm{bulk}}(\tau_{\mathrm{ep}})$ obeys Propositions~\ref{prop:ch16-wall2-eintra} and~\ref{prop:ch16-snr-bridge} on $(2\delta_{\parallel,\mathrm{mix}}^2, 2\delta_{\perp,\mathrm{mix}}^2)$. When $E_{\mathrm{bulk}}^{\mathrm{pt}} = \mathbb{R}^d$, the mixed dispersion prefactor tightens from $1 + \frac{40}{\delta_{\mathrm{data}}}$ to $1 + \frac{20}{\pi_{\min,\pi}\delta_{\mathrm{data}} N}$ without the factor~$2$. On static sub-class macro-valleys ($M_{\mathrm{val}} > C$), Theorem~\ref{thm:ch10-unseen-test-generalization} retains the inter-valley term with prefactor $8/r_c^2 \le 18$ for $r_c := \pi_{\mathrm{val}}(c)/\mu_{\omega_{\mathrm{data}}}(V_c) \in [\frac{2}{3}, 2]$ and margin split $0 < \Delta_{\mathrm{val}} < \gamma_{\mathrm{tr}}^{\mathrm{bulk}} - \gamma_{\mathrm{test}}$. Because Corollary~\ref{cor:ch16-end-to-end-ratchet}'s global continuous-Borel non-vacuity witness (Appendix~\ref{app:proofs}) covers general depth $2 \le L \le L_{\max}$, $C \ge 2$ classes, and~\textup{(\textbf{M1})+(\textbf{M2})} stacks while bounding hidden feature dispersion in worst-case operator norm via $M_{\mathrm{wc}}$, its Phase-II variance cap is $V_{\mathrm{cap}}^{\mathrm{II}} = \min\bigl(\varepsilon_{\mathrm{goal}}^2/(64(\Lambda_W^{\mathrm{II}})^2),\, \frac{1}{4}\mu_{\mathrm{aug}}\bigr)$ (scaling linearly with $\mu_{\mathrm{aug}}$; Appendix~\ref{app:proofs}), complementing Corollary~\ref{cor:ch16-equal-rate-macroscopic-enclosure}'s $1 : 1$ equal-rate two-layer $\JMk{3}$ regime below, where cone-aligned opposite-half-space silencing achieves an $\varepsilon_{\mathrm{goal}}$-independent macroscopic test ball $r_b = \frac{1}{4}\|\mu\|_2 = \Theta(\|\mu\|_2)$.

\paragraph{End-to-end equal-rate positively homogeneous $\JMk{3}$ enclosure.}
Complementing Corollary~\ref{cor:ch16-end-to-end-ratchet}---which encloses arbitrary Borel laws across general depth $2 \le L \le L_{\max}$, $C \ge 2$ classes, and general~\textup{(\textbf{M1})+(\textbf{M2})} stacks via Theorem~\ref{thm:ch10-autonomous-m2-cesgd}---Main Theorem~I\textup{(1)} (Theorem~\ref{thm:ch15-unfrozen-euler-ratchet}\textup{(1)}) discharges the complementary $1 : 1$ equal-rate two-layer positively homogeneous $\JMk{3}$ regime directly onto macroscopic $\Theta(\|\mu\|_2)$ test balls without hidden-layer freezing or phase switching. Identify the scalar score $f_{\theta}(x)$ with binary logits $(f_{\theta}(x), 0)$ so $\gamma_{\mathrm{margin}} = y f_{\theta}(x)$ and $\mathcal{R}_{\pi,\gamma_{\mathrm{test}}}(f_\theta) = \pi(\{y f_\theta(x) \le \gamma_{\mathrm{test}}\})$.

\begin{corollary}[Equal-Rate $1:1$ Positively Homogeneous $\JMk{3}$ Macroscopic-Ball Test-Risk Enclosure]
\label{cor:ch16-equal-rate-macroscopic-enclosure}
Let $f_\theta(x) = \sum_{j=1}^m w_{2,j}\,\phi_+(\langle w_{1,j}, x\rangle)$ ($\phi_+(z) = \max(z, 0) \in \JMk{3}$, $m \ge 1$, $x \in \mathbb{R}^d$) be trained on the balanced antipodal pair $(+\mu, -\mu)$ ($y_\pm = \pm 1$) along a tie-free axis $\mu \in \mathbb{R}^d \setminus \{0\}$ from data-blind i.i.d.\ Rademacher initialization $w_{1,j}(0) \in \{\pm\sigma_1/\sqrt{d}\}^d$, $w_{2,j}(0) \in \{\pm\sigma_2\}$ ($\sigma_1, \sigma_2 > 0$, $\sigma := \max(\sigma_1, \sigma_2)$) at exact $1 : 1$ equal rate $\eta_1 = \eta_2 = \eta \in (0, 2\|\mu\|_2^{-1}]$, with zero hidden-layer freeze ball, zero phase switching, and discrete binary gate $\mathbf{1}_{z > 0} \in \{0, 1\}$. Conditioned on $G_+, G_- \neq \emptyset$ (probability $\ge 1 - 2(3/4)^m$), for any $0 < \varepsilon_{\mathrm{goal}} < \frac{1}{2}$ and stopping step $\tau$ meeting per-prototype logistic loss $\log(1 + e^{-y f_{\theta_\tau}(y\mu)}) \le \varepsilon_{\mathrm{goal}}$ (guaranteed for all $\tau \ge T$ by Theorem~\ref{thm:ch15-unfrozen-euler-ratchet}\textup{(1)}), write $\gamma_{\mathrm{tr}} := \log(\varepsilon_{\mathrm{goal}}^{-1} - 1) > 0$ and fix any target test margin $0 \le \gamma_{\mathrm{test}} < \gamma_{\mathrm{tr}}$. Then:
\leavevmode
\begin{enumerate}[label=\textup{(\arabic*)},leftmargin=2.2em,itemsep=2pt]
  \item \emph{Transverse invariance, prototype margin, and global Lipschitzness:} For every $j \in [m]$ and $t \ge 0$, the orthogonal projection onto $\mu^\perp$ is preserved identically ($w_{1,j,\perp}(t) \equiv w_{1,j,\perp}(0)$). At step $\tau$, both prototypes satisfy $y f_{\theta_\tau}(y\mu) \ge \gamma_{\mathrm{tr}} > 0$ (indeed $\ge \log((e^{\varepsilon_{\mathrm{goal}}} - 1)^{-1}) > 0$ for all $0 < \varepsilon_{\mathrm{goal}} < \log 2$), and $f_{\theta_\tau}$ obeys $|f_{\theta_\tau}(x) - f_{\theta_\tau}(x')| \le L_{\mathrm{Lip}}(\theta_\tau)\|x - x'\|_2$ ($\forall x, x' \in \mathbb{R}^d$) with
  \[
    0 \;<\; L_{\mathrm{Lip}}(\theta_\tau)
    \;:=\; \sum_{j=1}^m |w_{2,j}(\tau)|\,\|w_{1,j}(\tau)\|_2
    \;\le\; \frac{1}{2}\sum_{j=1}^m \bigl(w_{2,j}(\tau)^2 + \|w_{1,j}(\tau)\|_2^2\bigr).
  \]
  \item \emph{Unconditional ball enclosure:} Let $\pi$ be any unseen test law (either an arbitrary size-independent finite population $\mathcal{X}_{\mathrm{pop}}$ or any Borel probability law) supported on the antipodal balls $\overline{B}_2^d(+\mu, r_b) \cup \overline{B}_2^d(-\mu, r_b)$ with labels $y(x) = \pm 1$ on $\overline{B}_2^d(\pm\mu, r_b)$. Whenever $r_b < (\gamma_{\mathrm{tr}} - \gamma_{\mathrm{test}})/L_{\mathrm{Lip}}(\theta_\tau)$, we have $y f_{\theta_\tau}(x) > \gamma_{\mathrm{test}}$ everywhere on the support and hence zero unseen test margin error $\mathcal{R}_{\pi,\gamma_{\mathrm{test}}}(f_{\theta_\tau}) = 0$. At boundary equality $r_b \le (\gamma_{\mathrm{tr}} - \gamma_{\mathrm{test}})/L_{\mathrm{Lip}}(\theta_\tau)$, we have $\pi(\{y f_{\theta_\tau}(x) < \gamma_{\mathrm{test}}\}) = 0$, and $\mathcal{R}_{\pi,\gamma_{\mathrm{test}}}(f_{\theta_\tau}) = 0$ whenever $\pi(\partial B_2^d(\pm\mu, r_b)) = 0$.
  \item \emph{Macroscopic $\Theta(\|\mu\|_2)$ ball radius under small initialization:} Whenever $\sigma^2 \le (\gamma_{\mathrm{tr}} - \gamma_{\mathrm{test}})/(16 m \|\mu\|_2)$, transverse preservation and opposite-cone silencing certify $y f_{\theta_\tau}(x) > \gamma_{\mathrm{test}}$ strictly across $\overline{B}_2^d(+\mu, r_b) \cup \overline{B}_2^d(-\mu, r_b)$, giving $\mathcal{R}_{\pi,\gamma_{\mathrm{test}}}(f_{\theta_\tau}) = 0$ for every
  \[
    r_b \;\le\; \min\!\Bigl(\tfrac{1}{4},\; \frac{\gamma_{\mathrm{tr}} - \gamma_{\mathrm{test}}}{2\sqrt{2}\,\gamma_{\mathrm{tr}}}\Bigr)\|\mu\|_2.
  \]
  In particular, for every $0 \le \gamma_{\mathrm{test}} \le (1 - \frac{\sqrt{2}}{2})\gamma_{\mathrm{tr}}$ (including classification risk $\gamma_{\mathrm{test}} = 0$), the certified radius attains the macroscopic scale $r_b = \frac{1}{4}\|\mu\|_2 = \Theta(\|\mu\|_2)$, independently of group imbalance $|G_+|/|G_-|$ and stopping overshoot.
\end{enumerate}
\end{corollary}

In Corollary~\ref{cor:ch16-equal-rate-macroscopic-enclosure}\textup{(3)}, notice that the factor $\sigma_1$ bounds the frozen transverse norm $\|w_{1,j,\perp}(0)\|_2 \le \sigma_1$ identically for all $t \ge 0$; once active longitudinal growth drives $|a_j(\tau)| \ge \sigma$, opposite-sign units satisfy $\langle w_{1,j}(\tau), x\rangle < 0$ identically throughout $\overline{B}_2^d(+\mu, \frac{1}{4}\|\mu\|_2)$, decoupling each class ball completely from arbitrarily large growth on the opposing class (when $w_{1,j,\perp}(0) = 0$, the collinear macroscopic identity $f_{\theta_\tau}(\mu) - f_{\theta_\tau}(-\mu) = L_{\mathrm{Lip}}(\theta_\tau)\|\mu\|_2$ holds with equality).

\paragraph{Data-Laplacian kernel integration and dynamical $2^P \to C$ valley fusion.}
Proposition~\ref{prop:ch16-wall2-eintra}\textup{(1)}'s $2 \times 2$ contraction holds pointwise for every pair $(x, x')$, either globally under $M_{\mathrm{wc}}$ or on $E_{\mathrm{bulk}}^{\mathrm{pt}} \times E_{\mathrm{bulk}}^{\mathrm{pt}}$ under $\eta_{\mathrm{c},0}$. Integrating that bound against $K_c(x, x')\,\mathrm{d}\mu_c(x)\,\mathrm{d}\nu_c(x') \ge 0$ controls $m_L^{-1}\mathcal{E}_{\mu_c,\nu_c}(\tilde{h}_L)$ and $m_L^{-1}\mathcal{E}_{\mu,W}(\tilde{h}_L)$ in Definition~\ref{def:ch16-anisotropic-floor} by $C_\parallel(\tau)\mathcal{E}_{\mu_c,\nu_c}(x_\parallel) + C_\perp(\tau)\mathcal{E}_{\mu_c,\nu_c}(x_\perp)$, where $C_\perp(\tau) = O\bigl(c_{\mathrm{trans}}^{2(L-1)} + \eta_{\mathrm{c}}^2(\lambda_+^{\mathrm{Per}})^{2(L-1)}\bigr)$ (Appendix~\ref{app:proofs}). On multimodal distributions with $M_{\mathrm{val}} > C$, covering all $M_{\mathrm{val}}$ sub-valleys statically in input space would scale with $M_{\mathrm{val}} \log(M_{\mathrm{val}}/\delta_{\mathrm{data}})$. When the sub-valleys carry positive-definite second-moment covariance contrast on a $P$-dimensional signal subspace $U \subseteq \mathbb{R}^d$ ($U_0^\top\Delta\Sigma_{\mathrm{val}}(\pi)\,U_0 \succ 0$ for an orthonormal basis $U_0 \in \mathbb{R}^{d \times P}$ of $U$), Chapter~\ref{sec:antilazy-ratchet-metric}'s Rademacher power folding lifts all $2^P$ disconnected positive pockets onto a separated Layer-$1$ representation before readout closure, eliminating both the inter-sub-valley Dirichlet penalty and the $2^P$ sample factor.

\begin{corollary}[Autonomous $2^P \to C$ Multimodal Valley Fusion and Unseen Test-Risk Enclosure]
\label{cor:ch16-multimodal-folding-enclosure}
Consider the zero-centroid $M_{\mathrm{val}} = 2^P + 1 > C = 2$ balanced multimodal Borel probability family $\pi$ of Main Theorem~II (Theorem~\ref{thm:ch15-multimodal-power-folding}) on $\mathbb{R}^d = U \oplus U^\perp$, where $U \subseteq \mathbb{R}^d$ has dimension $P$ ($1 \le P \le d$) and orthonormal basis matrix $U_0 \in \mathbb{R}^{d \times P}$ ($U_0^\top U_0 = I_P$). Write $x = x_U + x_\perp$ with positive-pocket scale $R_U > 0$, transverse bound $\|x_\perp\|_2 \le \rho$, zero first-order centroid contrast $X_{\mathrm{val}}(\pi) = 0$ (all affine predictors floored at logistic loss $\ge \log 2$), and signal-subspace covariance contrast $U_0^\top\Delta\Sigma_{\mathrm{val}}(\pi)\,U_0 = (R_U^2/P) I_P \succ 0$. Under Section~\ref{sec:ch15-unfrozen-ratchet}'s data-blind Rademacher initialization, simultaneous unfrozen training to stopping time $\tau$, and Proposition~\ref{prop:ch16-snr-bridge}'s readout-alignment premise ($\rho_{\mathrm{align}}^{\mathrm{eff}}(\tau) > 0$), for per-step empirical batch size $N_{\mathrm{step}} = O\bigl(P(1 + \rho^2/R_U^2)/\delta_{\mathrm{data}} + C\log(C/\delta_{\mathrm{data}})\bigr)$ (certifying step-$0$ SNR dominance free of $d$ and $2^P$, and totaling
\[
  N_{\mathrm{tot}} \;=\; T_{\mathrm{amp}}\,N_{\mathrm{step}} \;=\; O\!\Bigl(\gamma^{-1}\bigl(\log(d/P) + 1\bigr)\Bigl[\frac{P(1 + \rho^2/R_U^2)}{\delta_{\mathrm{data}}} + C\log\frac{C}{\delta_{\mathrm{data}}}\Bigr]\Bigr)
\]
samples across $T_{\mathrm{amp}}$ fresh streaming batches), with probability at least $1 - \delta_{\mathrm{init}} - \delta_{\mathrm{data}}$ over $\Omega_{\mathrm{data}} \times \Omega_{\mathrm{rad}}$:
\begin{enumerate}[label=\textup{(\arabic*)},leftmargin=2.2em,itemsep=2pt]
  \item \emph{Layer-$1$ valley fusion and canonical class-fiber reduction ($2^P + 1 \to C = 2$):} Data-blind Rademacher second-jet power amplification (Main Theorem~II, Theorem~\ref{thm:ch15-multimodal-power-folding}\textup{(2)}) lifts the $2^P$ disconnected positive sub-valleys onto a separated Layer-$1$ representation with strictly positive empirical feature-contrast floor $\sigma_{\min}(\hat{H}_{1,\mathrm{val}}) > 0$ in $T_{\mathrm{amp}} = O\bigl(\gamma^{-1}\log(d/P)\bigr)$ steps. Under the canonical class-fiber partition $M_{\mathrm{val}} = C = 2$ ($V_c = y^{-1}(c)$), the empirical reference $\hat{f}_{V_c}^\mu$ is constant across each $V_c$, so inter-fiber Dirichlet energy vanishes identically ($\mathcal{E}_{\mu_{\omega,c}}(\hat{f}_{V_c}^\mu) \equiv 0$) and all residual cross-pocket and $x_\perp$ variation enters $\mathcal{E}_{\mathrm{intra}}(\tau)$ directly.
  \item \emph{Pocket-count-free unseen test-risk enclosure:} Composing Main Theorem~I's unfrozen trajectory arrival at $r_{\mathrm{task}} = 1$ (Theorem~\ref{thm:ch15-unfrozen-euler-ratchet}\textup{(2)}: $\mathcal{L}_{\mathrm{CE}}(\theta_\tau) \le \varepsilon_{\mathrm{goal}}$ and $\gamma_{\mathrm{margin}}(\hat{f}_{V_c}^\mu, c) \ge \gamma_{\mathrm{tr}} > \gamma_{\mathrm{test}}$) with the canonical single-fiber ($M_{\mathrm{val}} = C$) enclosure of Theorem~\ref{thm:ch10-unseen-test-generalization} ($\mathcal{E}_{\mu_{\omega,c}}(\hat{f}_{V_c}^\mu) \equiv 0$, eliminating $1/\lambda_{\mathrm{pop}}$, $1/\kappa_{\mathrm{cov},\pi}$, $K_{\max}$, and $\Delta_{\mathrm{val}}$) via Lemma~\ref{lem:ch16-valley-test-ceiling}\textup{(1)} and Proposition~\ref{prop:ch16-snr-bridge} ($\theta_{\mathrm{split}} = 1$) encloses unseen population test risk in terms of the terminal feature-to-dispersion ratio $\mathrm{SNR}_T^{-1}$,
  \[
    \mathcal{R}_{\pi,\gamma_{\mathrm{test}}}(f_{\theta_\tau})
    \;\le\; \frac{2}{(\gamma_{\mathrm{tr}} - \gamma_{\mathrm{test}})^2}\,\mathcal{E}_{\mathrm{intra}}(\tau)
    \;\le\; \frac{2}{\rho_{\mathrm{align}}^{\mathrm{eff}}(\tau)}\,\mathrm{SNR}_T^{-1},
  \]
  strictly independent of the flat sub-valley count $2^P$ (and at most logarithmic in $d$ across $N_{\mathrm{tot}}$).
\end{enumerate}
\end{corollary}

Corollary~\ref{cor:ch16-multimodal-folding-enclosure} combines Main Theorem~II's Layer-$1$ covariance folding concentration with Main Theorem~I\textup{(2)}'s unfrozen cone arrival and the canonical single-fiber ($M_{\mathrm{val}} = C = 2$) enclosure ($\mathcal{E}_{\mu_{\omega,c}}(\hat{f}_{V_c}^\mu) \equiv 0$, free of $1/\lambda_{\mathrm{pop}}$, $1/\kappa_{\mathrm{cov},\pi}$, $K_{\max}$, and $\Delta_{\mathrm{val}}$). In the sample threshold, $P/\delta_{\mathrm{data}}$ bounds within-$U$ pocket-sampling variance even at $\rho = 0$, $P(\rho^2/R_U^2)/\delta_{\mathrm{data}}$ bounds transverse cross-noise Chebyshev variance, and $C\log(C/\delta_{\mathrm{data}})$ certifies Lemma~\ref{lem:ch16-macro-valley-concentration}\textup{(2)}'s two-fiber coverage. Once Layer~$1$ separates the $2^P$ antipodal positive pockets from the negative fiber with $\sigma_{\min}(\hat{H}_{1,\mathrm{val}}) > 0$, test-risk transfer evaluates on $C = 2$ pure-label class fibers rather than $2^P + 1$ disconnected Euclidean clusters, absorbing residual cross-pocket and $x_\perp$ fluctuations into $\mathcal{E}_{\mathrm{intra}}(\tau)$. Chapter~\ref{sec:dimensional-collapse} (Theorem~\ref{thm:ch17-xor-tree-staircase-boundary}) proves that this low-order second-jet exposure marks the exact polynomial learnability boundary separating learnable staircase quotients from flat-spectrum XOR trees.

\paragraph{Rate features of $N_{\min}^{\mathrm{macro}}$.}
Three features govern Lemma~\ref{lem:ch16-macro-valley-sample-cert} and Corollary~\ref{cor:ch16-end-to-end-ratchet}. First, $N_{\min}^{\mathrm{macro}}$ depends only on $(C, \pi_{\min,\pi}, \sigma_{\parallel,\pi}^2, \sigma_{\min}(X_{\mathrm{val}}(\pi)), \delta_{\mathrm{data}})$, with zero dependence on $d$, $r_{\mathrm{low}}$, or any fine cell scale $r_{\mathrm{cell}}$. Second, under second moments alone, Markov bounds carry the factor $10/\delta_{\mathrm{data}}$; Corollary~\ref{cor:ch16-moment-concentration} removes this $\delta_{\mathrm{data}}^{-1}$ prefactor under a finite fourth moment or bounded valley radius. Third, on balanced classes ($\pi_{\min,\pi} = 1/C$), $N_{\min}^{\mathrm{macro}}$ scales as $\Omega(C\log(C/\delta_{\mathrm{data}}))$ whenever $\sigma_{\parallel,\pi}^2 = 0$ or on discrete quotient DAGs (Theorem~\ref{thm:ch17-hierarchical-quotient-collapse} and~\eqref{eq:ch17-terminal-c-sample}). On continuous valleys with $\sigma_{\parallel,\pi}^2 > 0$ and fixed total energy $\|X_{\mathrm{val}}(\pi)\|_F^2 \le R_{X,\pi}^2$ (so $\sigma_{\min}(X_{\mathrm{val}}(\pi))^2 \le R_{X,\pi}^2/(C - 1)$), the second branch of~\eqref{eq:ch16-nmin-macro} scales as $\Omega\bigl(C^2\sigma_{\parallel,\pi}^2/(\delta_{\mathrm{data}} R_{X,\pi}^2)\bigr)$, improving to $\Omega\bigl(C^2\sigma_{\parallel,\pi}^2\log(C/\delta_{\mathrm{data}})/R_{X,\pi}^2\bigr)$ under bounded valley radius.

\begin{corollary}[Finite-Moment and Bounded-Valley Concentration]
\label{cor:ch16-moment-concentration}
Let $Z_1, \dots, Z_N$ be i.i.d.\ nonnegative random variables with $\mathbb{E}[Z_i] \le \mu_2$ ($\mu_2 > 0$) and sample mean $\bar{Z}_N := \frac{1}{N}\sum_{i=1}^N Z_i$, and fix $\delta \in (0, 1)$.
\begin{enumerate}[label=\textup{(\arabic*)},leftmargin=2.2em,itemsep=2pt]
  \item \emph{Finite fourth-moment Chebyshev:} If $\mathbb{E}[Z_i] = \mu_2$ and $\mathrm{Var}(Z_i) \le V_4$ ($V_4 > 0$), then $|\bar{Z}_N - \mu_2| \le \sqrt{V_4/(N\delta)}$ with probability at least $1 - \delta$; in particular,
  \[
    N \;\ge\; \frac{V_4}{\mu_2^2\,\delta}
    \;\implies\;
    \mathbb{P}\bigl(\bar{Z}_N \le 2\mu_2\bigr) \;\ge\; 1 - \delta.
  \]
  \item \emph{Bounded-valley Chernoff--Hoeffding:} If $0 \le Z_i \le R_{\mathrm{val}}^2$, then $\mathbb{P}(\bar{Z}_N > 2\mu_2) \le e^{-N\mu_2/(3 R_{\mathrm{val}}^2)}$, giving $\mathbb{P}(\bar{Z}_N \le 2\mu_2) \ge 1 - \delta$ for $N \ge \frac{3 R_{\mathrm{val}}^2}{\mu_2}\log\frac{1}{\delta}$, and with probability at least $1 - \delta$,
  \[
    \bar{Z}_N \;\le\; \Bigl(1 + \frac{R_{\mathrm{val}}^2}{\mu_2}\sqrt{\frac{\log(1/\delta)}{2N}}\Bigr)\mu_2.
  \]
\end{enumerate}
\end{corollary}

In part~\textup{(1)}, $M_{4,\pi} := \mathbb{E}_\pi[\|x\|_2^4] < \infty$ implies $\mathbb{E}_\pi[\|x - \mu_{y(x)}\|_2^4] \le 16 M_{4,\pi}$ by Jensen's inequality; part~\textup{(2)} applies whenever $\|x - \mu_c\|_2 \le R_{\mathrm{val}}$. Applying part~\textup{(1)} (or part~\textup{(2)}) to Events~\textup{(E2)--(E4)} at $\delta = \delta_{\mathrm{data}}/10$ replaces the $10/\delta_{\mathrm{data}}$ Markov factor by $1 + O(1/\sqrt{N\delta_{\mathrm{data}}})$ (or $1 + O(\sqrt{\log(1/\delta_{\mathrm{data}})/N})$). Empirical energy is then capped at $2 R_{X,\pi}^2$ and dispersion at $2(\sigma_{\parallel,\pi}^2 + \sigma_{\perp,\pi}^2)$ once $N = \Omega(1/\delta_{\mathrm{data}})$ (or $N = \Omega(\log(C/\delta_{\mathrm{data}}))$ jointly with~\textup{(E1)}).

\begin{remark}[Uncut Macro-Valleys versus Ambient $\mathbb{R}^d$ Meshes]
\label{rem:ch16-intrinsic-cell-cover}
Keeping each pure-label class fiber $V_c$ as an uncut macro-valley ($M_{\mathrm{val}} = C$) removes fine $\varepsilon$-net coverings completely. Proposition~\ref{prop:ch16-wall2-eintra}'s anisotropic filter damps uncovered transverse sensitivity via direct contraction $(c_{\mathrm{trans}}/\lambda_{\mathrm{coh}})^{2(L-1)}$ plus $\eta_{\mathrm{c}}^2$-scaled cross-leakage across $2 \le L \le L_{\max}$, certified from $t = 0$ by Proposition~\ref{prop:ch16-t0-perron-discharge}. Transverse spread $\sigma_{\perp,\pi}$ may therefore exceed $\sigma_{\parallel,\pi}$ by order $(\lambda_{\mathrm{coh}}/c_{\mathrm{trans}})^{L-1}$ without splitting $V_c$ into $\varepsilon^{-d}$ boxes. Chapter~\ref{sec:dimensional-collapse} quantifies this relief across ambient collapse ($d \to r_{\mathrm{low}}$), hierarchical Data-DAG quotient collapse, and spectral search collapse.
\end{remark}

Together, Theorem~\ref{thm:ch10-unseen-test-generalization}, Propositions~\ref{prop:ch16-effective-lipschitz-borel}--\ref{prop:ch16-snr-bridge}, and Corollaries~\ref{cor:ch16-end-to-end-ratchet}--\ref{cor:ch16-multimodal-folding-enclosure} establish Table~\ref{tab:uniform-vs-ratchet-enclosure}'s finite \emph{Ratchet Enclosure}. Hypothesis-space covering numbers, ambient cell meshes, and layerwise operator-norm products all drop out, enclosing unseen test risk directly through the $2 \times 2$ anisotropic filter, dynamical $2^P \to C$ valley fusion, and $\mathrm{SNR}_T^{-1}$.

%% file: chapters/ch16b_dimensional_collapse/index.tex
\section{Dimensional Collapse}
\label{sec:dimensional-collapse}

Chapter~\ref{sec:ratchet-enclosure-chapter} replaced uniform convergence with pathwise \emph{Ratchet Enclosure} on uncut macro-valleys $\{V_c\}_{c=1}^C$. Evaluating the stopped predictor $f_{\theta_{\tau_{\mathrm{ep}}}}$ against the observer-side valley kernel $K$ achieves a $(d, r_{\mathrm{low}}, r_{\mathrm{cell}})$-free sample threshold $N \ge N_{\min}^{\mathrm{macro}}$ alongside dynamical $2^P \to C$ multimodal valley fusion (Theorem~\ref{thm:ch10-unseen-test-generalization}, Proposition~\ref{prop:ch16-wall2-eintra}, and Corollaries~\ref{cor:ch16-end-to-end-ratchet}--\ref{cor:ch16-multimodal-folding-enclosure}). Yet a central geometric question remains: \emph{in ambient dimension $d = 10^3$ or $10^5$, how does a neural network escape the Euclidean volume curse $(R/\delta)^d$, when does that relief hold autonomously, and where does it meet an exact boundary?}

\begin{figure}[ht]
\centering
\resizebox{0.98\textwidth}{!}{\input{figures/fig25_dimensional_collapse.tex}}
\caption{Three-stage dimensional collapse $d \to r_{\mathrm{low}} \to C - 1$: \textbf{Stage~1}~projects ambient $\mathbb{R}^d$ cylinders onto the low-frequency subspace $U_{\mathrm{low}}$ without meshing $U_{\mathrm{low}}^\perp$; \textbf{Stage~2}~collapses flat product covering complexity along tree-like Data-DAG quotients ($\sum_\ell M_\ell$); \textbf{Stage~3}~locks the terminal $(C - 1)$-dimensional class-readout contrast across separated macro-valleys $V_1, \dots, V_C$ (illustrated for $C = 3$; the dashed Stage~1 $\to$ Stage~2 arrow marks Stage~2's learned-quotient premise $\delta_{\mathrm{quot}}$, where Theorem~\ref{thm:ch17-xor-tree-staircase-boundary} establishes autonomous polynomial-sample discovery on stagewise-exposed staircase Data-DAGs contrasted sharply with the binary XOR-tree parity barrier).}
\label{fig:three-stage-dimensional-collapse}
\end{figure}
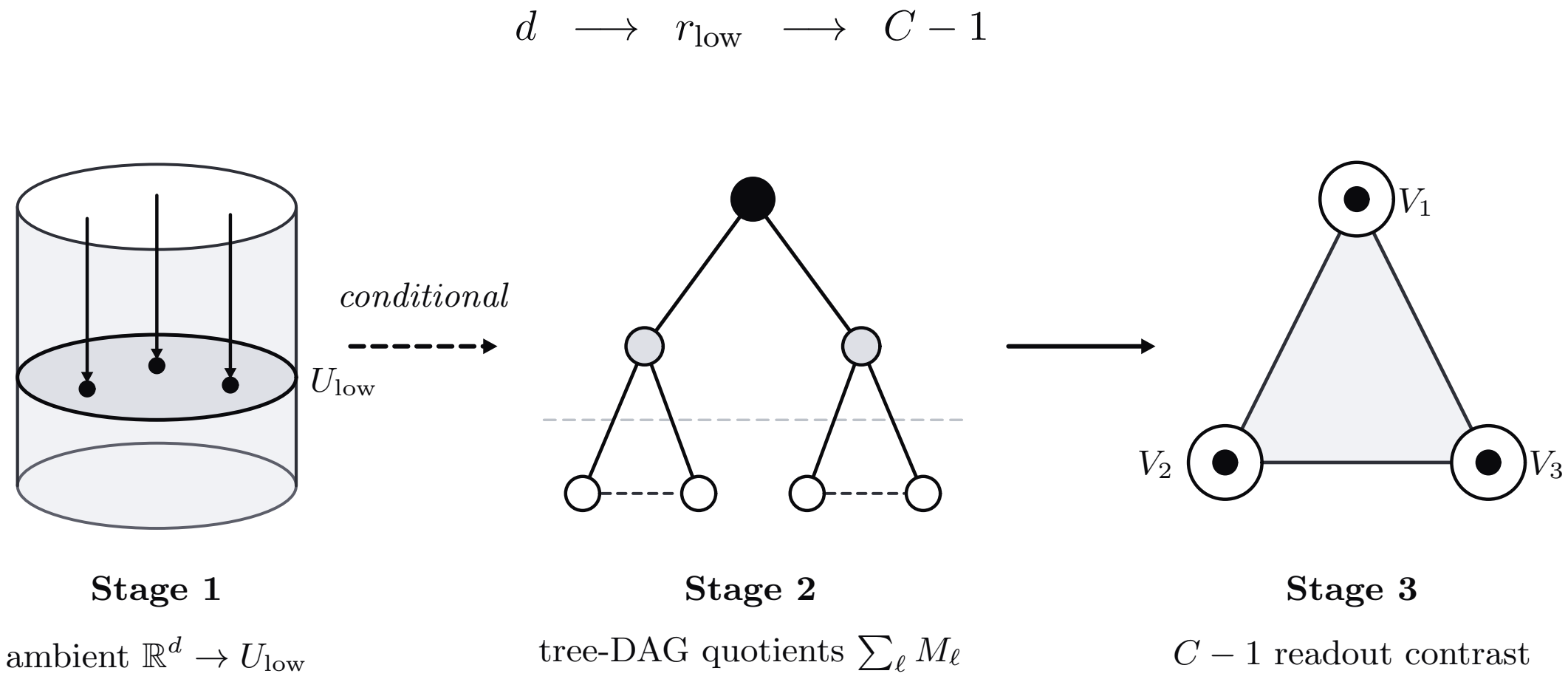

Classical nonparametric estimators cannot avoid the Euclidean volume barrier. Covering an ambient $d$-dimensional ball of radius $R$ at resolution $\delta$ requires at least $(R/\delta)^d$ isotropic cells. Methods such as $k$-nearest neighbors, radial-basis kernels, and isotropic tangent kernels must populate every nuisance coordinate before local smoothness transfers a label. Neural networks trained on structured data overcome that volume bound strictly \emph{through the Data Laplacian}~\textup{(\textbf{T1})}, via three serially compounding dimensional collapses (Figure~\ref{fig:three-stage-dimensional-collapse}).

\paragraph{Stage~1: Ambient collapse ($d \to r_{\mathrm{low}}$).}
Decompose each uncut class fiber $V_c$ ($M_{\mathrm{val}} = C$) orthogonally as $x = x_\parallel + x_\perp \in U_{\mathrm{low}} \oplus U_{\mathrm{low}}^\perp$ along a low-frequency subspace $U_{\mathrm{low}} \subseteq \mathbb{R}^d$ of dimension $r_{\mathrm{low}} \in \{1, \dots, d - 1\}$. Two regimes sit cleanly inside this split. In the single-block flat-valley regime, $U_{\mathrm{low}} = U_{\mathrm{task}} := \mathrm{col}(X_{\mathrm{val}}(\pi))$ has rank $r_{\mathrm{low}} = r_{\mathrm{out}} := r_{\mathrm{contrast}} = C - 1 = r_{\mathrm{task}}$. Zero-centroid tasks ($X_{\mathrm{val}}(\pi) = 0$) carrying second-moment contrast ($\Delta\Sigma_{\mathrm{val}}(\pi) \neq 0$), such as low-order XOR, concentric shells, or $2^P$-pocket clusters, lift onto Layer-$1$ class fibers through Phase-$0$ second-jet birth and Rademacher power folding (Proposition~\ref{prop:ch15-phase-zero-birth}, Theorem~\ref{thm:ch15-multimodal-power-folding}, and Corollary~\ref{cor:ch16-multimodal-folding-enclosure}). In the hierarchical Data-DAG regime, $U_{\mathrm{low}}$ spans all coarse semantic factors below cut depth $r_0$ (Theorems~\ref{thm:10-4-dag}--\ref{thm:10-5-bundling}), with $r_{\mathrm{low}} = r_{\mathrm{factor}} := \sum_{\ell=1}^L r_\ell \le \dim V_{r_0}$, preserving every latent factor for Stage~2.

In both regimes, the $(d - r_{\mathrm{low}})$-dimensional nuisance complement $U_{\mathrm{low}}^\perp$ remains completely uncut at macro-valley count $M_{\mathrm{val}} = C$ and threshold $N \ge N_{\min}^{\mathrm{macro}}$. Proposition~\ref{prop:ch16-wall2-eintra}'s width-normalized $2 \times 2$ anisotropic spatial filter damps transverse dispersion across finite depth $2 \le L \le L_{\max}$: direct variance contracts as $(c_{\mathrm{trans}}/\lambda_{\mathrm{coh}})^{2(L-1)}$ while cross-leakage scales with $\eta_{\mathrm{c}}^2(\lambda_+^{\mathrm{Per}}/\lambda_{\mathrm{coh}})^{2(L-1)}$. On uniform plain stacks, $\lambda_{\mathrm{coh}} \le a \le \lambda_+^{\mathrm{Per}}$ holds and~\eqref{eq:ch16-t0-perron-discharge} certifies $\lambda_+^{\mathrm{Per}} < \lambda_{\mathrm{ub}}$ for any envelope $\lambda_{\mathrm{ub}} > \max(a, c_{\mathrm{trans}})$, while depths beyond $L_{\max}$ use residual skip branches per Proposition~\ref{prop:hinge-transport-residual}\textup{(2)} (Section~\ref{sec:ch17-stage1-ambient}).

\paragraph{Stage~2: Hierarchical quotient collapse ($r_{\mathrm{low}} \to \sum_\ell |S_{\ell-1}|M_\ell \to C$).}
Stage~2 consumes Stage~1's uncut macro-valleys $\{V_c\}_{c=1}^C$ and split $x = x_\parallel + x_\perp$ directly. Even after ambient nuisance coordinates vanish, a flat product cover over $L$ discrete semantic factors of dimensions $r_1, \dots, r_L$ ($r_{\mathrm{factor}} = \sum_{\ell=1}^L r_\ell = r_{\mathrm{low}}$) scales exponentially as $\prod_{\ell=1}^L M_\ell$. Along a hierarchical Data-DAG quotient chain (Theorems~\ref{thm:10-4-dag}--\ref{thm:10-5-bundling}), local factor resolution replaces that product with an additive descriptor sum $\sum_{\ell=1}^L |S_{\ell-1}|M_\ell$, and terminal test risk encloses at $M_{\mathrm{final}} = C$ once the stack executes the quotient contraction (Theorem~\ref{thm:ch17-terminal-macro-valley-enclosure}). Theorem~\ref{thm:ch17-xor-tree-staircase-boundary} establishes the exact Stage~2 learnability boundary: on two-stage coarse-plus-multimodal-fine staircase Data-DAGs with stagewise low-order shell exposure ($\sigma_{\min}(X_{\mathrm{val},C}) > 0$ followed by $U_F^\top\Delta\Sigma_{\mathrm{val},F}\,U_F \succ 0$), gradient descent discharges autonomous $2^P \to C$ quotient discovery in $(d, 2^P)$-free polynomial samples and $2^P$-free, $O(\gamma^{-1}\log(d/P))$ logarithmic amplification steps, contrasted sharply with the binary XOR-tree parity barrier where linear local table size $O(d)$ alone composes into global parity ($D_{\mathrm{Lap}}(y) = 1$, $X_{\mathrm{val}} = 0$, and $\Delta\Sigma_{\mathrm{val}} = 0$ for $L \ge 2$; Section~\ref{sec:ch17-stage2-hierarchical}).

\paragraph{Stage~3: Combinatorial search collapse ($\binom{d}{r_{\mathrm{out}}} \to$ spectral Ratchet).}
Knowing that an $r_{\mathrm{out}}$-dimensional contrast subspace $U_{\mathrm{task}} = \mathrm{col}(X_{\mathrm{val}}(\pi)) \subseteq U_{\mathrm{low}}$ exists does not reveal which of the $\binom{d}{r_{\mathrm{out}}} \ge (d/r_{\mathrm{out}})^{r_{\mathrm{out}}}$ coordinate subsets carries signal. Step-$0$ coherent shear alignment (Theorem~\ref{thm:ch10-autonomous-m2-cesgd}) extracts $U_{\mathrm{task}}$ in one gradient average without subset enumeration. Exponential cross-entropy quenching $(C - 1)e^{-\gamma}$ and dormant-fiber orthogonality (Theorem~\ref{thm:ch10-bregman-margin-loss}\textup{(2)} and Proposition~\ref{prop:ch13-exponential-vs-quadratic}\textup{(2)}) then lock resolved coarse modes without disturbing dormant fibers (Section~\ref{sec:ch17-stage3-spectral}).

\paragraph{Boundary, converse, and epistemic tiers.}
Together, Theorem~\ref{thm:ch17-xor-tree-staircase-boundary} and Remark~\ref{rem:ch17-single-block-vs-multistage} separate unrestricted circuits of linear table size from stagewise-exposed Data-DAG hierarchies that gradient descent learns autonomously. Section~\ref{sec:ch17-stage4-converse} then establishes the global converse: whenever the Data-Laplacian spectrum flattens, as on high-order parity, random labels, or pseudorandom hashes, all three collapse stages switch off and memorization without transfer returns, preparing Chapter~\ref{sec:necessity-sufficiency}.

Each result in this chapter carries an explicit epistemic tier from Section~\ref{sec:intro-glossary}. Proposition~\ref{prop:ch17-macro-valley-count}, Lemma~\ref{lem:ch17-macro-valley-concentration}, Theorem~\ref{thm:ch17-hierarchical-quotient-collapse}, Theorem~\ref{thm:ch17-xor-tree-staircase-boundary}\textup{(1)}, Lemma~\ref{lem:ch17-subset-enumeration-barrier}, Proposition~\ref{prop:ch17-ce-locking}, Proposition~\ref{prop:ch17-curse-return-converse}, and Proposition~\ref{prop:ch17-parity-witness} are \textbf{[Unconditional Identity]} laws. Theorem~\ref{thm:ch17-cylindrical-collapse}, Corollary~\ref{cor:ch17-pure-transverse-depth}, Proposition~\ref{prop:ch17-multifactor-ambient-collapse}, Lemma~\ref{lem:ch17-quotient-telescope}, Theorem~\ref{thm:ch17-terminal-macro-valley-enclosure}, Theorem~\ref{thm:ch17-xor-tree-staircase-boundary}\textup{(2)}, and Proposition~\ref{prop:ch17-spectral-search-collapse} are \textbf{[Conditional Regime Dynamics]} laws (with joint probability at least $1 - \delta_{\mathrm{init}} - \delta_{\mathrm{data}}$ over $\Omega_{\mathrm{data}} \times \Omega_{\mathrm{rad}}$ in Theorem~\ref{thm:ch17-cylindrical-collapse} and $1 - \delta_{\mathrm{init}}$ over $\Omega_{\mathrm{rad}}$ in Proposition~\ref{prop:ch17-spectral-search-collapse}). Complete proofs appear in Appendix~\ref{app:proofs}.

\input{chapters/ch16b_dimensional_collapse/s01_ambient_cylindrical_collapse}
\input{chapters/ch16b_dimensional_collapse/s02_hierarchical_quotient_collapse}
\input{chapters/ch16b_dimensional_collapse/s03_spectral_search_collapse}
\input{chapters/ch16b_dimensional_collapse/s04_return_of_the_curse}

%% file: figures/fig25_dimensional_collapse.tex
\begingroup
\linespread{1.0}\selectfont\normalfont\normalsize
\setlength{\unitlength}{1pt}%
\setlength{\parindent}{0pt}%
\definecolor{ink}{rgb}{0.04,0.04,0.05}%
\definecolor{slate}{rgb}{0.18,0.19,0.22}%
\definecolor{muted}{rgb}{0.24,0.25,0.28}%
\providecommand{\partsc}[1]{}\renewcommand{\partsc}[1]{{\small\color{slate}P{\scriptsize\kern0.05em A\kern0.05em R\kern0.05em T}~#1}}%
\providecommand{\partch}[1]{}\renewcommand{\partch}[1]{{\scalebox{0.90}{\small\itshape\color{slate} #1}}}%
\providecommand{\partnm}[1]{}\renewcommand{\partnm}[1]{{\small\bfseries\color{ink} #1}}%
\providecommand{\ptitle}[2]{}\renewcommand{\ptitle}[2]{{\small\textbf{(#1)}\ \textit{#2}}}%
\providecommand{\flbl}[1]{}\renewcommand{\flbl}[1]{{\small #1}}%
\providecommand{\fbf}[1]{}\renewcommand{\fbf}[1]{{\small\bfseries #1}}%
\providecommand{\fit}[1]{}\renewcommand{\fit}[1]{{\scalebox{0.90}{\small\itshape\color{slate} #1}}}%
\providecommand{\axlbl}[1]{}\renewcommand{\axlbl}[1]{{\footnotesize\color{slate} #1}}%
\providecommand{\fsm}[1]{}\renewcommand{\fsm}[1]{{\footnotesize #1}}%
\providecommand{\fsmbf}[1]{}\renewcommand{\fsmbf}[1]{{\footnotesize\bfseries #1}}%
\vbox to 206.00bp{\hbox to 456.00bp{\color{ink}%
  \begin{picture}(456.00,206.00)(0,0)%
    \put(0,0){\includegraphics[width=456.00bp,height=206.00bp]{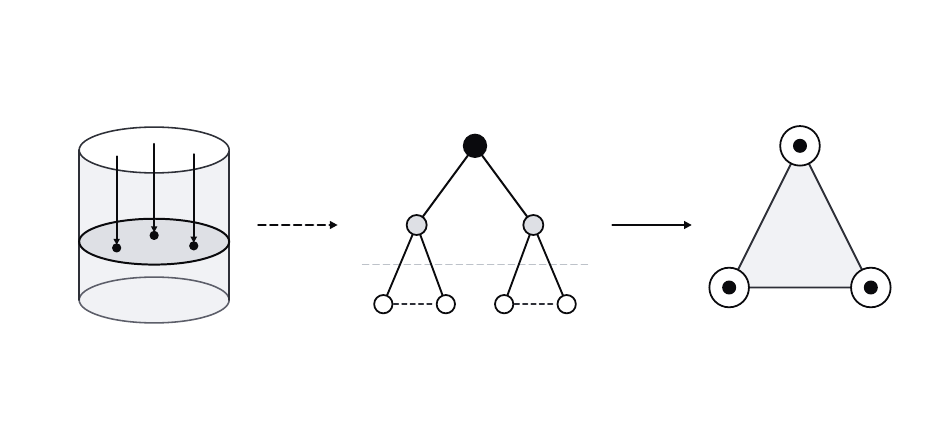}}%
    \put(68.00,178.00){\parbox{320.00bp}{\centering {\normalsize\textbf{$d \;\;\longrightarrow\;\; r_{\mathrm{low}} \;\;\longrightarrow\;\; C - 1$}}}}
    \put(114.00,86.50){\parbox{32.00bp}{\raggedright \fsm{$U_{\mathrm{low}}$}}}
    \put(117.00,109.00){\parbox{52.00bp}{\centering {\footnotesize\itshape conditional}}}
    \put(20.00,32.00){\parbox{108.00bp}{\centering \fsmbf{Stage 1}}}
    \put(10.00,16.00){\parbox{128.00bp}{\centering \fsm{ambient $\mathbb{R}^d \to U_{\mathrm{low}}$}}}
    \put(169.00,32.00){\parbox{118.00bp}{\centering \fsmbf{Stage 2}}}
    \put(160.00,16.00){\parbox{136.00bp}{\centering \fsm{tree-DAG quotients $\sum_\ell M_\ell$}}}
    \put(396.00,133.00){\parbox{24.00bp}{\raggedright \fsm{$V_1$}}}
    \put(314.00,65.00){\parbox{24.00bp}{\raggedleft \fsm{$V_2$}}}
    \put(430.00,65.00){\parbox{24.00bp}{\raggedright \fsm{$V_3$}}}
    \put(325.00,32.00){\parbox{118.00bp}{\centering \fsmbf{Stage 3}}}
    \put(316.00,16.00){\parbox{136.00bp}{\centering \fsm{$C - 1$ readout contrast}}}%
  \end{picture}\hss}\vss}%
\endgroup

%% file: chapters/ch16b_dimensional_collapse/s01_ambient_cylindrical_collapse.tex
\subsection{Stage~1: Dropping Ambient Dimension}
\label{sec:ch17-stage1-ambient}

Generalization never requires tiling $\mathbb{R}^d$ with a fine $\varepsilon$-net. Remark~\ref{rem:ch16-intrinsic-cell-cover} observed that Proposition~\ref{prop:ch16-wall2-eintra}'s width-normalized $2 \times 2$ anisotropic spatial filter damps transverse dispersion across depth. We now make that observation quantitative directly on the $M_{\mathrm{val}} = C$ uncut macro-valleys $\{V_c\}_{c=1}^C$, with zero $L^\infty$ input caps, zero fourth-moment assumptions, and zero fine-mesh truncation.

The geometric contrast is direct. An isotropic $\delta$-ball cover in $\mathbb{R}^d$ spends a factor of $(R/\delta)$ along every orthogonal nuisance coordinate where the coherent task bundle vanishes. Let $U_{\mathrm{low}} \subseteq \mathbb{R}^d$ denote the \emph{Data-Laplacian low-frequency task subspace} of dimension $r_{\mathrm{low}} := \dim U_{\mathrm{low}} \in \{1, \dots, d - 1\}$. Leaving each pure-label macro-valley $V_c$ uncut and splitting inputs orthogonally as $x = x_\parallel + x_\perp \in U_{\mathrm{low}} \oplus U_{\mathrm{low}}^\perp$ eliminates both ambient meshing and core/fringe truncation at once. Within zero-centroid symmetric tasks ($X_{\mathrm{val}}(\pi) = 0$), pure parity circuits satisfy both $X_{\mathrm{val}}(\pi) = 0$ and $\Delta\Sigma_{\mathrm{val}}(\pi) = 0$ and lie beyond both first- and second-order contrasts, whereas second-moment tasks ($\Delta\Sigma_{\mathrm{val}}(\pi) \neq 0$, such as concentric radial shells or $2^P$ pockets) are lifted autonomously via second-jet contrast birth and Rademacher power folding (Proposition~\ref{prop:ch15-phase-zero-birth}, Theorem~\ref{thm:ch15-multimodal-power-folding}, and Corollary~\ref{cor:ch16-multimodal-folding-enclosure}).

\noindent\textbf{Macro-valley population setup.}
Let $\pi$ be a Borel probability measure on $X = \mathbb{R}^d$ ($d \ge 2$), partitioned into $C \ge 2$ uncut Borel-measurable pure-label macro-valleys $V_c := \{x \in X : y(x) = c\}$ ($M_{\mathrm{val}} = C$) with masses $\pi_{\mathrm{val}}(c) := \pi(V_c) \ge \pi_{\min,\pi} > 0$ and conditional laws $\pi_c(\cdot) := \pi(\cdot \mid y = c)$. Write $X_{\mathrm{val}}(\pi) \in \mathbb{R}^{d \times r_{\mathrm{out}}}$ for the population class-contrast matrix ($r_{\mathrm{out}} := r_{\mathrm{contrast}} = C - 1 = r_{\mathrm{task}} \ge 1$, $\sigma_{\min}(X_{\mathrm{val}}(\pi)) > 0$) and $U_{\mathrm{task}}(\pi) := \mathrm{col}(X_{\mathrm{val}}(\pi))$.

\begin{definition}[Uncut Macro-Valley Orthogonal Decomposition]
\label{def:ch17-cylindrical-cover}
Under the macro-valley setup above, fix a subspace $U_{\mathrm{low}} \subseteq \mathbb{R}^d$ of dimension $1 \le r_{\mathrm{low}} < d$ with orthonormal frame $Q_{\mathrm{low},\pi} \in \mathbb{R}^{d \times r_{\mathrm{low}}}$ and orthogonal projectors $P_{U_{\mathrm{low}}} := Q_{\mathrm{low},\pi}Q_{\mathrm{low},\pi}^\top$ and $P_{U_{\mathrm{low}}^\perp} := I_d - P_{U_{\mathrm{low}}}$. We specialize $U_{\mathrm{low}}$ to either:
\begin{enumerate}[label=\textup{(\roman*)},leftmargin=2em,itemsep=3pt,topsep=3pt]
  \item \emph{Single-block flat-valley:} $U_{\mathrm{low}} = U_{\mathrm{task}}(\pi) = \mathrm{col}(X_{\mathrm{val}}(\pi))$, with $r_{\mathrm{low}} = r_{\mathrm{out}} = C - 1$ and $Q_{\mathrm{low},\pi} = Q_{0,\pi}$.
  \item \emph{Hierarchical Data-DAG:} $U_{\mathrm{low}}$ spans the $L$-stage coarse semantic coordinates below cut depth $r_0$ (Theorems~\ref{thm:10-4-dag}--\ref{thm:10-5-bundling}), with $r_{\mathrm{low}} = r_{\mathrm{factor}} := \sum_{\ell=1}^L r_\ell \le \dim V_{r_0}$ and $U_{\mathrm{task}}(\pi) \subseteq U_{\mathrm{low}}$.
\end{enumerate}
Decompose $x = x_\parallel + x_\perp$ with $x_\parallel := P_{U_{\mathrm{low}}} x$, $x_\perp := P_{U_{\mathrm{low}}^\perp} x$, conditional means $\mu_{\parallel,c} := \mathbb{E}_{\pi_c}[x_\parallel]$ and $\mu_{\perp,c} := \mathbb{E}_{\pi_c}[x_\perp]$, and finite $L^2(\pi)$ moments
\[
  \sigma_{\parallel,\pi}^2 \;:=\; \mathbb{E}_\pi\bigl[\|x_\parallel - \mu_{\parallel,y}\|_2^2\bigr],
  \qquad
  \sigma_{\perp,\pi}^2 \;:=\; \mathbb{E}_\pi\bigl[\|x_\perp - \mu_{\perp,y}\|_2^2\bigr],
  \qquad
  R_{X,\pi}^2 \;\ge\; \mathbb{E}_\pi\bigl[\|x\|_2^2\bigr].
\]
\end{definition}

Definition~\ref{def:ch17-cylindrical-cover} allows arbitrary non-atomic continuous laws such as $\mathrm{vol}|_{[0,1]^d}$ and is strictly \emph{pre-training}. It depends solely on $(X, \pi)$ and $U_{\mathrm{low}}$, never inspects $\omega_{\mathrm{data}} \sim \pi^{\otimes N}$, and discards zero probability mass. Orthogonality yields $\sum_{c=1}^C \pi_{\mathrm{val}}(c)\mathrm{Var}_{\pi_c}(x) = \sigma_{\parallel,\pi}^2 + \sigma_{\perp,\pi}^2 \le R_{X,\pi}^2$ with no $L^\infty$ norm cap on $\|x_\parallel\|_2$ or $\|x_\perp\|_2$. When nuisance variance is isotropic across coordinates, we write $\sigma_0^2 \ge 0$ for any constant obeying $\mathrm{Cov}_{\pi_c}(x_\perp) \preceq \sigma_0^2 P_{U_{\mathrm{low}}^\perp}$ for all $c \in [C]$ (noting that fixed total transverse energy $\sigma_{\perp,\pi}^2 < \infty$ corresponds to $\sigma_0^2 = O(1/d)$ across $d - r_{\mathrm{low}}$ isotropic coordinates).

\begin{proposition}[Macro-Valley Count vs.\ Isotropic Volume Curse]
\label{prop:ch17-macro-valley-count}
Under Definition~\ref{def:ch17-cylindrical-cover} with $d > r_{\mathrm{low}} \ge 1$, the uncut macro-valley partition $\{V_c\}_{c=1}^C$ satisfies
\begin{equation}
  M_{\mathrm{val}} \;=\; C,
  \qquad
  \min_{c \in [C]} \pi(V_c) \;\ge\; \pi_{\min,\pi},
  \qquad
  \pi\Bigl(X \setminus \bigsqcup_{c=1}^C V_c\Bigr) \;=\; 0,
  \label{eq:ch17-cylindrical-cover-bound}
\end{equation}
strictly independent of $d$, $r_{\mathrm{low}}$, and any spatial mesh resolution $r_{\mathrm{cell}}$. By contrast, every isotropic $\delta$-ball cover of an ambient Euclidean ball $B_2^d(R) \subset \mathbb{R}^d$ ($R > 0$, $\delta > 0$) obeys $M_{\mathrm{iso}} \ge (R/\delta)^d$.
\end{proposition}

\paragraph{Stage-1 statistical and stopped-operator setup.}
We now assemble the finite-sample and stopped-network quantities shared by our Stage-1 enclosure results. Adopt the~\textup{(\textbf{M1})+(\textbf{M2})} setting of Corollary~\ref{cor:ch16-end-to-end-ratchet} (Theorem~\ref{thm:ch10-autonomous-m2-cesgd} and Proposition~\ref{prop:ch16-wall2-eintra}), including the Phase-I dispersion premise $\mathcal{E}_{\mu_{\omega_{\mathrm{data}}},W}(x)/\lambda_{\mathrm{tr}} \le \varepsilon_{\mathrm{disp}}^{\mathrm{I}}$ and balanced-regime calibration $R_X^2 := \frac{10}{\delta_{\mathrm{data}}}R_{X,\pi}^2$. Assume $U_{\mathrm{task}}(\pi) \subseteq U_{\mathrm{low}}$ and $\sigma_{\min}(X_{\mathrm{val}}(\pi)) > 0$. Fix failure budgets $\delta_{\mathrm{init}}, \delta_{\mathrm{data}} \in (0, 1)$, target $\varepsilon_{\mathrm{goal}} \in (\varepsilon_{\mathrm{floor},\mathrm{pop}}^{\mathrm{aniso}}, \pi_{\min,\pi}/8)$, bulk margin $\gamma_{\mathrm{tr}}^{\mathrm{bulk}} := \log(\pi_{\min,\pi}/(8\varepsilon_{\mathrm{goal}})) > \max(0, \gamma_{\mathrm{test}})$, gap ratio $\theta_{\mathrm{gap}} := (\gamma_{\mathrm{tr}}^{\mathrm{bulk}} - \gamma_{\mathrm{test}})/\gamma_{\mathrm{tr}}^{\mathrm{bulk}} > 0$, and sample size
\begin{equation}
  N \;\ge\; N_{\min}^{\mathrm{macro}}
  \;:=\;
  \max\!\Biggl(
    \Bigl\lceil\frac{12}{\pi_{\min,\pi}}\log\!\Bigl(\frac{4 C}{\delta_{\mathrm{data}}}\Bigr)\Bigr\rceil,\;\;
    \Bigl\lceil\frac{250\,\sigma_{\parallel,\pi}^2}{\pi_{\min,\pi}\,\delta_{\mathrm{data}}\,\sigma_{\min}(X_{\mathrm{val}}(\pi))^2}\Bigr\rceil
  \Biggr).
  \label{eq:ch17-cylindrical-sample}
\end{equation}
If $U_{\mathrm{task}}(\pi) \not\subseteq U_{\mathrm{low}}$, replace $\sigma_{\parallel,\pi}^2$ in~\eqref{eq:ch17-cylindrical-sample} by $\sigma_{\parallel,\pi}^2 + \sigma_{\perp,\pi}^2$.

Retain Corollary~\ref{cor:ch16-end-to-end-ratchet}'s mixed orthogonal dispersions $\delta_{\parallel,\mathrm{mix}}^2, \delta_{\perp,\mathrm{mix}}^2$, which tighten via~\textup{(E5)--(E6)} on global filters $E_{\mathrm{bulk}}^{\mathrm{pt}} = \mathbb{R}^d$. Set $E_{\mathrm{bulk},c}^{\mathrm{pt}} := V_c \cap E_{\mathrm{bulk}}^{\mathrm{pt}}$, and put $(\tilde{\delta}_\parallel^2, \tilde{\delta}_\perp^2) := (2\delta_{\parallel,\mathrm{mix}}^2, 2\delta_{\perp,\mathrm{mix}}^2)$ on a strict subset $E_{\mathrm{bulk}}^{\mathrm{pt}} \subsetneq \mathbb{R}^d$, tightening to $(\delta_{\parallel,\mathrm{mix}}^2, \delta_{\perp,\mathrm{mix}}^2)$ when $E_{\mathrm{bulk}}^{\mathrm{pt}} = \mathbb{R}^d$. Whenever $\mu_{\omega_{\mathrm{data}},c}(E_{\mathrm{bulk},c}^{\mathrm{pt}}) \ge \frac{1}{2}$, define $\hat{h}_c^{\mu,\mathrm{bulk}}(\tau_{\mathrm{ep}}) := \mathbb{E}_{\mu_{\omega_{\mathrm{data}},c}(\cdot\mid E_{\mathrm{bulk},c}^{\mathrm{pt}})}[\tilde{h}_L(\cdot; \tau_{\mathrm{ep}})]$ and the bulk intra-valley feature energy
\[
  \bar{\mathcal{E}}_{\mathrm{intra}}^{\mathrm{feat,bulk}}(\tau_{\mathrm{ep}})
  \;:=\;
  m_L^{-1}\sum_{c=1}^C \pi_{\mathrm{val}}(c)\,\mathbb{E}_{x\sim\pi_c}\!\bigl[\mathbf{1}_{E_{\mathrm{bulk},c}^{\mathrm{pt}}}(x)\,\|\tilde{h}_L(x; \tau_{\mathrm{ep}}) - \hat{h}_c^{\mu,\mathrm{bulk}}(\tau_{\mathrm{ep}})\|_2^2\bigr],
\]
omitting $\mathbf{1}_{E_{\mathrm{bulk},c}^{\mathrm{pt}}}$ under the unconditional global worst-case filter $M_{\mathrm{wc}}$.

Let $(\hat{c}_{\mathrm{trans},1}, c_{\mathrm{trans}}, \lambda_{\mathrm{coh}}, a, b, b_1, \eta_{\mathrm{c}}, \lambda_+^{\mathrm{Per}}, c_{\mathrm{sig}})$ and $W_{\mathrm{out},\mathrm{coh}}$ be Proposition~\ref{prop:ch16-wall2-eintra}'s stopped-operator parameters at $\tau_{\mathrm{ep}}$ in the active frame $Q_{0,\mu}$. Here $\theta_0$ denotes the principal angle between $Q_{0,\mu}$ and $U_{\mathrm{low}}$, and heterogeneous stage shear ranks $k_j \ge 0$ (Definition~\ref{def:ch14-outlier-secant-div}\textup{(2)}) step down to $Q_{L,\mathrm{coh}} \in \mathbb{R}^{m_L \times r_{\mathrm{out}}}$. Assume $\sigma_{\min}(W_{\mathrm{out},\mathrm{coh}}) > 0$, $\gamma_{\mathrm{tr}}^{\mathrm{bulk}} \ge c_{\mathrm{sig}}\sigma_{\min}(W_{\mathrm{out},\mathrm{coh}})\lambda_{\mathrm{coh}}^L$, $0 \le c_{\mathrm{trans}} < \lambda_{\mathrm{coh}}$ (without requiring $a < \lambda_{\mathrm{coh}}$), and $a > c_{\mathrm{trans}}$ or $b\,\eta_{\mathrm{c}} > 0$ whenever $\eta_{\mathrm{c}} > 0$. Define the stopped-operator constants
\[
  \begin{aligned}
    \lambda_+^{\mathrm{Per}} &\;:=\; \tfrac{1}{2}\Bigl(a + c_{\mathrm{trans}} + \sqrt{(a - c_{\mathrm{trans}})^2 + 4 b\,\eta_{\mathrm{c}}}\Bigr),
    &\quad
    K_{\mathrm{mix}} &\;:=\; 1 + \frac{b^2}{(\lambda_+^{\mathrm{Per}} - c_{\mathrm{trans}})^2}, \\
    \kappa_{\mathrm{out}} &\;:=\; \frac{\sqrt{m_L}\|P_C W_{\mathrm{out}}(\tau_{\mathrm{ep}})\|_{\mathrm{op}}}{\sigma_{\min}(W_{\mathrm{out},\mathrm{coh}})},
    &\quad
    C_{\mathrm{read}}^{\mathrm{macro}} &\;:=\; \frac{2\,\kappa_{\mathrm{out}}^2}{\theta_{\mathrm{gap}}^2\,c_{\mathrm{sig}}^2},
  \end{aligned}
\]
matching Proposition~\ref{prop:ch16-snr-bridge}'s $0$-homogeneous $\mathrm{SNR}_T^{-1}$ bridge at $\theta_{\mathrm{split}} = 1$. With Stage-$1$ coupling $\delta_{\parallel,1} \le a_1\delta_{\parallel,\mu} + \eta_{\mathrm{c},1}\delta_{\perp,\mu}$ ($0 \le \eta_{\mathrm{c},1} \le \hat{c}_{\mathrm{trans},1}$) and active-frame rotated dispersions $\delta_{\parallel,\mu}^2 \le 2\tilde{\delta}_\parallel^2 + 2(\sin^2\theta_0)\tilde{\delta}_\perp^2$ and $\delta_{\perp,\mu}^2 \le 2(\sin^2\theta_0)\tilde{\delta}_\parallel^2 + 2\tilde{\delta}_\perp^2$, define the four frame-rotated filter constants
\begin{align}
  C_{\perp,\mathrm{dir}} &\;:=\; 8\bigl(b_1^2\sin^2\theta_0 + \hat{c}_{\mathrm{trans},1}^2\bigr),
  \qquad
  C_{\parallel,\mathrm{dir}} \;:=\; 8\bigl(b_1^2 + \hat{c}_{\mathrm{trans},1}^2\sin^2\theta_0\bigr), \nonumber\\
  C_{\perp,\mathrm{Per}} &\;:=\; 16 K_{\mathrm{mix}}\!\left(a_1^2\sin^2\theta_0 + \eta_{\mathrm{c},1}^2
    + \frac{\eta_{\mathrm{c}}^2}{(\lambda_+^{\mathrm{Per}} - c_{\mathrm{trans}})^2}\bigl(b_1^2\sin^2\theta_0 + \hat{c}_{\mathrm{trans},1}^2\bigr)\right), \nonumber\\
  C_{\parallel,\mathrm{Per}} &\;:=\; 16 K_{\mathrm{mix}}\!\left(a_1^2 + \eta_{\mathrm{c},1}^2\sin^2\theta_0
    + \frac{\eta_{\mathrm{c}}^2}{(\lambda_+^{\mathrm{Per}} - c_{\mathrm{trans}})^2}\bigl(b_1^2 + \hat{c}_{\mathrm{trans},1}^2\sin^2\theta_0\bigr)\right).
  \label{eq:ch17-rotated-constants}
\end{align}
Recall also Proposition~\ref{prop:ch16-t0-perron-discharge}'s $t = 0$ active-window coupling bound $\eta_{\mathrm{c},0} := (L_\sigma + \varepsilon_{\mathrm{dip}})(B_{\mathrm{res},\max} + \kappa_{\mathrm{sec}}\sqrt{\rho_{\mathrm{out}}^{\mathrm{pt}}}) + 4\sigma_{\mathrm{hid}}\varepsilon_{\mathrm{sec},U}$ on $E_{\mathrm{bulk}}^{\mathrm{pt}} \times E_{\mathrm{bulk}}^{\mathrm{pt}}$, alongside the unconditional global worst-case filter $M_{\mathrm{wc}}$ ($\eta_{\mathrm{c}} = c_{\mathrm{trans}}$).

\begin{lemma}[Six-Event Macro-Valley Concentration and Subspace Angle]
\label{lem:ch17-macro-valley-concentration}
Under Definition~\ref{def:ch17-cylindrical-cover} and~\eqref{eq:ch17-cylindrical-sample}, with probability at least $1 - \delta_{\mathrm{data}}$ over $\omega_{\mathrm{data}} \sim \Omega_{\mathrm{data}} := \pi^{\otimes N}$, every $c \in [C]$ satisfies $\mu_{\omega_{\mathrm{data}}}(V_c) \in [\frac{1}{2}, \frac{3}{2}]\pi_{\mathrm{val}}(c)$, together with
\[
  \frac{1}{N}\sum_{s=1}^N \|x_s\|_2^2 \le \frac{10}{\delta_{\mathrm{data}}}R_{X,\pi}^2,
  \qquad
  \frac{1}{N}\sum_{s=1}^N \|x_{s,\parallel} - \mu_{\parallel,y_s}\|_2^2 \le \frac{10}{\delta_{\mathrm{data}}}\sigma_{\parallel,\pi}^2,
\]
\[
  \frac{1}{N}\sum_{s=1}^N \|x_{s,\perp} - \mu_{\perp,y_s}\|_2^2 \le \frac{10}{\delta_{\mathrm{data}}}\sigma_{\perp,\pi}^2,
  \qquad
  \sigma_{\min}\bigl(X_{\mathrm{val}}(\mu_{\omega_{\mathrm{data}}})\bigr) \ge \tfrac{1}{2}\sigma_{\min}\bigl(X_{\mathrm{val}}(\pi)\bigr).
\]
Moreover, in the single-block specialization $U_{\mathrm{low}} = U_{\mathrm{task}}(\pi)$, the principal angle $\theta_0$ between $U_{\mathrm{task}}(\mu_{\omega_{\mathrm{data}}})$ and $U_{\mathrm{task}}(\pi)$ satisfies
\begin{equation}
  \sin\theta_0
  \;\le\;
  \min\!\Biggl(1,\;\; \frac{2}{\sigma_{\min}(X_{\mathrm{val}}(\pi))}\sqrt{\frac{10(\sigma_{\parallel,\pi}^2 + \sigma_{\perp,\pi}^2)}{\pi_{\min,\pi}\,\delta_{\mathrm{data}}\,N}}\Biggr).
  \label{eq:ch17-subspace-angle}
\end{equation}
\end{lemma}

Whenever $N \ge \frac{250(\sigma_{\parallel,\pi}^2 + \sigma_{\perp,\pi}^2)}{\pi_{\min,\pi}\delta_{\mathrm{data}}\sigma_{\min}(X_{\mathrm{val}}(\pi))^2}$, bound~\eqref{eq:ch17-subspace-angle} tightens to $\sin\theta_0 \le \frac{2}{5}$. Composing Lemma~\ref{lem:ch17-macro-valley-concentration} with the Phase-I dispersion premise $\mathcal{E}_{\mu_{\omega_{\mathrm{data}}},W}(x)/\lambda_{\mathrm{tr}} \le \varepsilon_{\mathrm{disp}}^{\mathrm{I}}$ yields the autonomous single-block collapse theorem.

\begin{theorem}[Single-Block Ambient Dimensional Collapse]
\label{thm:ch17-cylindrical-collapse}
Adopt Definition~\ref{def:ch17-cylindrical-cover} in the single-block specialization ($U_{\mathrm{low}} = U_{\mathrm{task}}(\pi)$, $r_{\mathrm{low}} = r_{\mathrm{out}} = C - 1 = r_{\mathrm{task}}$) and the Stage-1 setup with sample size~\eqref{eq:ch17-cylindrical-sample}. Then, with probability at least $1 - \delta_{\mathrm{init}} - \delta_{\mathrm{data}}$ over $(\omega_{\mathrm{data}}, \omega_{\mathrm{init}}) \sim \Omega_{\mathrm{data}} \times \Omega_{\mathrm{rad}}$:
\begin{enumerate}[label=\textup{(\arabic*)},leftmargin=2.2em,itemsep=2pt]
  \item \emph{Autonomous arrival:} Deterministic epoch-partition CE-SGD (Theorem~\ref{thm:ch10-autonomous-m2-cesgd}) attains $\mathcal{L}_{\mathrm{CE}}(\theta_{\tau_{\mathrm{ep}}}) \le \varepsilon_{\mathrm{goal}}$ with $\gamma_{\mathrm{margin}}(\hat{f}_{V_c}^{\mu,\mathrm{bulk}}, c) \ge \gamma_{\mathrm{tr}}^{\mathrm{bulk}}$ whenever $\mu_{\omega_{\mathrm{data}},c}(E_{\mathrm{bulk},c}^{\mathrm{pt}}) \ge \frac{1}{2}$.
  \item \emph{Deterministic $t = 0$ filter discharge:} By Proposition~\ref{prop:ch16-t0-perron-discharge},
  \[
    c_{\mathrm{trans}} \le c_{\mathrm{trans},0} + L_\sigma B_{\mathrm{res},\max},
    \qquad
    \lambda_{\mathrm{coh}} \ge \lambda_{\mathrm{coh},0},
    \qquad
    \eta_{\mathrm{c}} \le \eta_{\mathrm{c},0},
  \]
  giving $c_{\mathrm{trans}} < \lambda_{\mathrm{coh}}$ whenever $\lambda_{\mathrm{coh},0} > c_{\mathrm{trans},0} + L_\sigma B_{\mathrm{res},\max}$.
  \item \emph{Unseen population risk:} On independent $\nu_{\omega'} \sim \pi^{\otimes N'}$ (zero discarded mass, zero inter-valley Dirichlet term),
  \begin{equation}
    \begin{aligned}
      \mathbb{E}_{\omega'}\bigl[\widehat{\mathcal{R}}_{\gamma_{\mathrm{test}}}(f_{\theta_{\tau_{\mathrm{ep}}}}, \nu_{\omega'})\bigr]
      &= \mathcal{R}_{\pi,\gamma_{\mathrm{test}}}(f_{\theta_{\tau_{\mathrm{ep}}}}) \\
      &\le \mathbb{P}_{x\sim\pi}\bigl((E_{\mathrm{bulk}}^{\mathrm{pt}})^c\bigr)
        + 2\sum_{c=1}^C \pi_{\mathrm{val}}(c)\,\mu_{\omega_{\mathrm{data}},c}\bigl((E_{\mathrm{bulk},c}^{\mathrm{pt}})^c\bigr) \\
      &\qquad + \frac{2\,\mathcal{E}_{\mathrm{intra}}^{\mathrm{bulk}}(\tau_{\mathrm{ep}})}{\theta_{\mathrm{gap}}^2(\gamma_{\mathrm{tr}}^{\mathrm{bulk}})^2}.
    \end{aligned}
    \label{eq:ch17-cylindrical-risk}
  \end{equation}
  \item \emph{Anisotropic filter contraction:} With~\eqref{eq:ch17-rotated-constants} (no $a < \lambda_{\mathrm{coh}}$ assumed),
  \begin{equation}
    \begin{aligned}
      \frac{2\,\mathcal{E}_{\mathrm{intra}}^{\mathrm{bulk}}(\tau_{\mathrm{ep}})}{\theta_{\mathrm{gap}}^2(\gamma_{\mathrm{tr}}^{\mathrm{bulk}})^2}
      &\le C_{\mathrm{read}}^{\mathrm{macro}}\lambda_{\mathrm{coh}}^{-2}\Biggl[
        \Bigl(\frac{c_{\mathrm{trans}}}{\lambda_{\mathrm{coh}}}\Bigr)^{\!2(L-1)}
          \bigl(C_{\perp,\mathrm{dir}}\tilde{\delta}_\perp^2 + C_{\parallel,\mathrm{dir}}\tilde{\delta}_\parallel^2\bigr) \\
      &\qquad + \Bigl(\frac{\lambda_+^{\mathrm{Per}}}{\lambda_{\mathrm{coh}}}\Bigr)^{\!2(L-1)}
          \bigl(C_{\perp,\mathrm{Per}}\tilde{\delta}_\perp^2 + C_{\parallel,\mathrm{Per}}\tilde{\delta}_\parallel^2\bigr)
      \Biggr].
    \end{aligned}
    \label{eq:ch17-cylindrical-gen-filter}
  \end{equation}
\end{enumerate}
\end{theorem}

Under the active-window bound $\eta_{\mathrm{c},0}$ of part~\textup{(2)}, both $E_{\mathrm{bulk}}^{\mathrm{pt}}$ tail probabilities in~\eqref{eq:ch17-cylindrical-risk} close via pure $L^2(\pi)$-Markov bounds from Corollary~\ref{cor:ch16-end-to-end-ratchet}; under the unconditional global worst-case filter $M_{\mathrm{wc}}$, one sets $\eta_{\mathrm{c}} = c_{\mathrm{trans}}$ in part~\textup{(2)} and both tail terms vanish identically. For the $t = 0$ ceiling substitution, any $\lambda_{\mathrm{ub}} > \max(a, c_{\mathrm{trans},0} + L_\sigma B_{\mathrm{res},\max})$ obeying~\eqref{eq:ch16-t0-perron-discharge} certifies $\lambda_+^{\mathrm{Per}} < \lambda_{\mathrm{ub}}$ (needed because submultiplicativity enforces $\lambda_{\mathrm{coh}} \le a$ on plain stacks), while part~\textup{(4)} separates direct $(c_{\mathrm{trans}}/\lambda_{\mathrm{coh}})^{2(L-1)}$ contraction from the $\eta_{\mathrm{c}}^2$-suppressed Perron cross-leakage term across $2 \le L \le L_{\max}$. Under Proposition~\ref{prop:ch16-snr-bridge}, replacing $C_{\mathrm{read}}^{\mathrm{macro}}\lambda_{\mathrm{coh}}^{-2L}$ by $2/(\rho_{\mathrm{align}}^{\mathrm{eff}}(\tau_{\mathrm{ep}})\bar{g}_{L,\mathrm{coh}}(\tau_{\mathrm{ep}}))$ recovers the $0$-homogeneous $\mathrm{SNR}_T^{-1}$ bound matching Theorem~\ref{thm:ch17-terminal-macro-valley-enclosure}.

\begin{corollary}[Pure Transverse Contraction and Logarithmic Depth]
\label{cor:ch17-pure-transverse-depth}
Under the event of Theorem~\ref{thm:ch17-cylindrical-collapse}, assume pure transverse invariance ($\eta_{\mathrm{c}} = 0$, $b_1 = 0$, $\sin\theta_0 = 0$) and Stage-$1$ bound $\delta_{\parallel,1} \le a_1\tilde{\delta}_\parallel$. Then
\begin{equation}
  \frac{2}{\theta_{\mathrm{gap}}^2\,(\gamma_{\mathrm{tr}}^{\mathrm{bulk}})^2}\,\mathcal{E}_{\mathrm{intra}}^{\mathrm{bulk}}(\tau_{\mathrm{ep}})
  \;\le\;
  2\,C_{\mathrm{read}}^{\mathrm{macro}}\!\left[\lambda_{\mathrm{coh}}^{-2}\,\hat{c}_{\mathrm{trans},1}^2\Bigl(\frac{c_{\mathrm{trans}}}{\lambda_{\mathrm{coh}}}\Bigr)^{\!2(L-1)}\tilde{\delta}_\perp^2
  + C_\parallel(\tau_{\mathrm{ep}})\,\tilde{\delta}_\parallel^2\right].
  \label{eq:ch17-cylindrical-trans-filter}
\end{equation}
The transverse term falls below any budget $\varepsilon_{\mathrm{trans}} > 0$ attainable within $2 \le L \le L_{\max}$ whenever $c_{\mathrm{trans}} = 0$ or
\begin{equation}
  L \;\ge\; 1 + \frac{\log\bigl(2 C_{\mathrm{read}}^{\mathrm{macro}}\,\hat{c}_{\mathrm{trans},1}^2\,\tilde{\delta}_\perp^2 / (\lambda_{\mathrm{coh}}^2\,\varepsilon_{\mathrm{trans}})\bigr)}{2\log(\lambda_{\mathrm{coh}}/c_{\mathrm{trans}})},
  \label{eq:ch17-log-depth}
\end{equation}
with $L = 2$ sufficing whenever the logarithm is non-positive.
\end{corollary}

In the coupled regime of~\eqref{eq:ch17-cylindrical-gen-filter}, whenever $\lambda_{\mathrm{ub}} > \max(a, c_{\mathrm{trans}})$ satisfies $b\,\eta_{\mathrm{c}} < (\lambda_{\mathrm{ub}} - a)(\lambda_{\mathrm{ub}} - c_{\mathrm{trans}})$, equivalence~\eqref{eq:ch16-perron-equiv} yields $\lambda_+^{\mathrm{Per}} < \lambda_{\mathrm{ub}}$; across finite depth $2 \le L \le L_{\max}$, direct transverse contraction $(c_{\mathrm{trans}}/\lambda_{\mathrm{coh}})^{2(L-1)}$ combines with small cross-leakage $C_{\perp,\mathrm{Per}} \propto \eta_{\mathrm{c}}^2$ so both terms fall below $\varepsilon_{\mathrm{trans}}$ whenever $\eta_{\mathrm{c}}$ is small (and in abstract $2 \times 2$ recurrences with $\max(a, c_{\mathrm{trans}}) < \lambda_{\mathrm{ub}} \le \lambda_{\mathrm{coh}}$, replacing $c_{\mathrm{trans}}$ by $\lambda_+^{\mathrm{Per}}$ in~\eqref{eq:ch17-log-depth} contracts both terms exponentially).

\begin{proposition}[Multi-Factor Hierarchical Ambient Collapse]
\label{prop:ch17-multifactor-ambient-collapse}
Adopt Definition~\ref{def:ch17-cylindrical-cover} for a general hierarchical subspace $U_{\mathrm{low}} \subseteq \mathbb{R}^d$ of dimension $r_{\mathrm{low}} = r_{\mathrm{factor}} \ge r_{\mathrm{out}}$, stepping down to $r_{\mathrm{out}}$ via heterogeneous stage shear ranks $k_j \ge 0$ (Definition~\ref{def:ch14-outlier-secant-div}\textup{(2)}), under the Stage-1 setup and sample size~\eqref{eq:ch17-cylindrical-sample}. Suppose the stopped network aligns its coherent bundle with $U_{\mathrm{low}}$ at principal angle $\theta_0$ (with $\theta_0 = 0$ on fixed $U_{\mathrm{low}}$), achieves $\mathcal{L}_{\mathrm{CE}}(\theta_{\tau_{\mathrm{ep}}}) \le \varepsilon_{\mathrm{goal}}$, and satisfies Proposition~\ref{prop:ch16-wall2-eintra}'s stopped-operator envelope ($0 \le c_{\mathrm{trans}} < \lambda_{\mathrm{coh}}$, with $a > c_{\mathrm{trans}}$ or $b\,\eta_{\mathrm{c}} > 0$ when $\eta_{\mathrm{c}} > 0$). Then on the event of Lemma~\ref{lem:ch17-macro-valley-concentration}---holding with probability at least $1 - \delta_{\mathrm{data}}$ over $\Omega_{\mathrm{data}}$, and $1 - \delta_{\mathrm{init}} - \delta_{\mathrm{data}}$ jointly with $\theta_0 \in \Omega_{\mathrm{good}}$---the risk and filter enclosures~\eqref{eq:ch17-cylindrical-risk}--\eqref{eq:ch17-log-depth} hold at macro-valley count $M_{\mathrm{val}} = C$, passing all $r_{\mathrm{low}}$ semantic factors intact into Stage~2.
\end{proposition}

\begin{remark}[Isotropic Nuisance Covariance Bonus]
\label{rem:ch17-isotropic-nuisance-bonus}
In Theorem~\ref{thm:ch17-cylindrical-collapse} ($Q_{0,\mu} \in \mathbb{R}^{d \times r_{\mathrm{out}}}$), under isotropic nuisance covariance $\mathrm{Cov}_{\pi_c}(x_\perp) \preceq \sigma_0^2 P_{U_{\mathrm{low}}^\perp}$, trace--rank duality yields the $(d - r_{\mathrm{low}})$-free leakage bound
\[
  \mathbb{E}_{\pi_c}\bigl[\|Q_{0,\mu}^\top(x_\perp - \mu_{\perp,c})\|_2^2\bigr]
  \;=\; \operatorname{tr}\!\bigl(Q_{0,\mu}^\top \mathrm{Cov}_{\pi_c}(x_\perp) Q_{0,\mu}\bigr)
  \;\le\; \sigma_0^2\,\|P_{U_{\mathrm{low}}^\perp} Q_{0,\mu}\|_F^2
  \;\le\; r_{\mathrm{out}}\,\sigma_0^2\,\sin^2\theta_0,
\]
saving a factor $(d - r_{\mathrm{low}})/r_{\mathrm{out}}$ over $(\sin^2\theta_0)\sigma_{\perp,\pi}^2$. In~\eqref{eq:ch17-cylindrical-gen-filter}, this replaces $\sigma_{\perp,\pi}^2$ by $r_{\mathrm{out}}\sigma_0^2$ in the population part of $\delta_{\parallel,\mu}^2$, tightening
\[
  \delta_{\parallel,\mu}^2
  \;\le\; 2\tilde{\delta}_\parallel^2 + 2 c_{\mathrm{bulk}}(\sin^2\theta_0)\bigl(r_{\mathrm{out}}\sigma_0^2 + \delta_{\perp,\mathrm{emp}}^2\bigr).
\]
Here $c_{\mathrm{bulk}} = 2$ and $\delta_{\perp,\mathrm{emp}}^2 := \frac{40}{\delta_{\mathrm{data}}}\sigma_{\perp,\pi}^2$ on strict subsets $E_{\mathrm{bulk}}^{\mathrm{pt}} \subsetneq \mathbb{R}^d$, while $c_{\mathrm{bulk}} = 1$ and $\delta_{\perp,\mathrm{emp}}^2 := \frac{20}{\pi_{\min,\pi}\delta_{\mathrm{data}} N}\sigma_{\perp,\pi}^2$ under global filters via~\textup{(E6)}. Thus the population parallel rotation term scales as $r_{\mathrm{out}}\sigma_0^2\sin^2\theta_0 = O(r_{\mathrm{out}} d\sigma_0^4 / N)$ instead of $O(d^2 / N)$.
\end{remark}

Stage~1 collapses the ambient nuisance complement $U_{\mathrm{low}}^\perp$ while preserving all $r_{\mathrm{low}} = r_{\mathrm{factor}} := \sum_{\ell=1}^L r_\ell$ coarse Data-DAG factors inside $U_{\mathrm{low}}$. Even after those $d - r_{\mathrm{low}}$ nuisance coordinates vanish, a flat product over $r_{\mathrm{factor}}$ semantic coordinates remains exponential in $r_{\mathrm{factor}}$, even on binary tasks where $r_{\mathrm{out}} = 1$. Stage~2 consumes Stage~1's uncut macro-valleys $\{V_c\}_{c=1}^C$ and orthogonal split directly to break that second exponential barrier through Chapter~\ref{sec:data-scaling}'s discrete hierarchical Data-DAG quotients.

%% file: chapters/ch16b_dimensional_collapse/s02_hierarchical_quotient_collapse.tex
\subsection{Stage~2: Hierarchical Quotients}
\label{sec:ch17-stage2-hierarchical}

Stage~1 removes all $d - r_{\mathrm{low}}$ ambient nuisance coordinates directly on the uncut macro-valleys $\{V_c\}_{c=1}^C$. In the hierarchical Data-DAG specialization, $U_{\mathrm{low}}$ has dimension $r_{\mathrm{low}} = r_{\mathrm{factor}} := \sum_{\ell=1}^L r_\ell \le \dim V_{r_0}$ rather than the terminal readout contrast rank $r_{\mathrm{out}} := r_{\mathrm{contrast}} = C - 1$. Stage~1 and Stage~2 therefore compose serially without destroying latent intermediate factors:
\[
  \begin{aligned}
    \mathbb{R}^d
    &\;\xrightarrow{\;\text{Stage~1}\;}\;
    U_{\mathrm{low}} \;\bigl(\dim = r_{\mathrm{low}} = r_{\mathrm{factor}}\bigr) \\
    &\;\xrightarrow{\;\text{Stage~2}\;}\;
    \sum_{\ell=1}^L |S_{\ell-1}|\,M_\ell
    \;\xrightarrow{\;\text{terminal}\;}\;
    M_{\mathrm{final}} = C
    \;\bigl(r_{\mathrm{out}} = C - 1\bigr).
  \end{aligned}
\]

Compositional tasks inside $U_{\mathrm{low}}$ still face a second exponential barrier because a flat product cover across $L$ semantic factors scales as $\prod_{\ell=1}^L M_\ell$. Structured signals escape this product barrier along a \emph{tree-like Data-DAG} (Definition~\ref{def:tree-like-data-dag}) whose labels factor through local discrete quotients, including zero-centroid second-moment quotients ($\Delta\Sigma_{\mathrm{val},\ell}|_{U_\ell} \succ 0$) folded by Rademacher second-jet amplification (Corollary~\ref{cor:ch16-multimodal-folding-enclosure}).

A clear distinction separates the global factor product from the staged representation. Even when $y(z_1, \dots, z_L)$ obeys a shallow tree of local rules, the input factor space $\prod_{\ell=1}^L \widehat{\mathcal{F}}_\ell$ still contains $\prod_{\ell=1}^L M_\ell$ distinct tuples. What collapses from a product to a sum is the number of \emph{local discrete quotient descriptors} across the staged stack. Once a depth-$L$ stack executes those quotients and folds intra-valley variation onto class prototypes, terminal test risk encloses at macro-valley count $M_{\mathrm{final}} = C$.

\paragraph{Discrete semantic factor spaces inside $U_{\mathrm{low}}$.}
Let $\pi$ be a Borel probability measure on a measurable input space $X^{(0)}$ with uncut class fibers $V_c := y^{-1}(c)$ ($M_{\mathrm{val}} = C \ge 2$, $\pi_{\mathrm{val}}(c) := \pi(V_c) \ge \pi_{\min,\pi} > 0$). Suppose Stage~1's projection $x \mapsto x_\parallel := P_{U_{\mathrm{low}}} x \in U_{\mathrm{low}}$ (Definition~\ref{def:ch17-cylindrical-cover}, $\dim U_{\mathrm{low}} = r_{\mathrm{low}} = r_{\mathrm{factor}} \le \dim V_{r_0}$) maps into a product of $L \ge 2$ metric factor spaces $(\mathcal{F}_\ell, d_\ell)$. Equip the product with $d_{\max}(z, z') := \max_{1 \le \ell \le L} d_\ell(z_\ell, z'_\ell)$ and $d_2(z, z') := (\sum_{\ell=1}^L d_\ell(z_\ell, z'_\ell)^2)^{1/2} \ge d_{\max}(z, z')$. Because $z_\ell(x) = z_\ell(P_{U_{\mathrm{low}}} x)$ holds on each $V_c$, the nuisance complement $U_{\mathrm{low}}^\perp$ is annihilated identically. Each factor carries a discrete quotient alphabet $\widehat{\mathcal{F}}_\ell$ of size $M_\ell := |\widehat{\mathcal{F}}_\ell| \ge 2$, or equivalently minimal covering number $M_\ell := \mathcal{N}(\mathcal{F}_\ell, d_\ell, \delta) \ge 2$ and maximal packing number $\mathcal{M}(\mathcal{F}_\ell, d_\ell, \delta)$ at semantic resolution $\delta > 0$.

\begin{definition}[Hierarchical Discrete Factor-Quotient Data-DAG Chain]
\label{def:ch17-hierarchical-quotient}
On the discrete semantic factor spaces inside $U_{\mathrm{low}}$ above, a \emph{depth-$L$ sequential quotient chain} is a factorization
\begin{equation}
  \begin{aligned}
    &X^{(0)} \xrightarrow{\;P_{U_{\mathrm{low}}}\;} U_{\mathrm{low}} \supseteq \prod_{\ell=1}^L \mathcal{F}_\ell
    \xrightarrow{\;q_1\;} X^{(1)} \xrightarrow{\;q_2\;} \cdots \xrightarrow{\;q_L\;} X^{(L)} \xrightarrow{\;\pi_y\;} \{1, \dots, C\}, \\
    &y \;=\; \pi_y \circ q_L \circ \cdots \circ q_1 \circ P_{U_{\mathrm{low}}},
  \end{aligned}
  \label{eq:ch17-quotient-chain}
\end{equation}
where each Borel-measurable stage map $q_\ell$ updates a running semantic summary $s_\ell = \psi_\ell(s_{\ell-1}, \tilde{z}_\ell) \in S_\ell$ from $\tilde{z}_\ell \in \widehat{\mathcal{F}}_\ell$ ($|\widehat{\mathcal{F}}_\ell| = M_\ell$) and discards $\tilde{z}_\ell$, so that $X^{(\ell)} = S_\ell \times \prod_{j=\ell+1}^L \mathcal{F}_j$. Here $|S_0| = 1$, $|S_L| = C$, $|S_\ell| \le S_{\max}$ ($S_{\max} \ge C$), and $|S_\ell| \ge 2$ for $1 \le \ell \le L - 1$ whenever all $L$ factors participate non-trivially. Its \emph{local quotient descriptor count} is $M_{\mathrm{hier}}^{\mathrm{chain}} := \sum_{\ell=1}^L |S_{\ell-1}|\,M_\ell$.
\end{definition}

Definition~\ref{def:ch17-hierarchical-quotient} implements Chapter~\ref{sec:data-scaling}'s subtree-aligned label bundling (Theorem~\ref{thm:10-5-bundling}). Every fiber collapsed by $q_\ell$ lies inside the label-bundle orthogonal complement $V_y^\perp$. Under Definition~\ref{def:tree-like-data-dag} with sub-gap diamond confluences $\varepsilon < \lambda_{r+1} - \lambda_r$ (Theorem~\ref{thm:10-4-dag}), coarse shells $r \le r_0$ remain spectrally separated from all fine shells $r > r_0$.

\begin{theorem}[Product-to-Sum Quotient Collapse and Spectral Cutoff]
\label{thm:ch17-hierarchical-quotient-collapse}
Under Definition~\ref{def:ch17-hierarchical-quotient}, let $X = X^{(0)}$ carry labels $y : X^{(0)} \to \{1, \dots, C\}$ ($C \ge 2$). Then:
\begin{enumerate}[label=\textup{(\arabic*)},leftmargin=2.2em,itemsep=2pt]
  \item \emph{Flat product barrier:} The $\delta$-covering number $M_{\mathrm{flat}} := \mathcal{N}\bigl(\prod_{\ell=1}^L \mathcal{F}_\ell, d_{\max}, \delta\bigr)$ obeys
  \begin{equation}
    \prod_{\ell=1}^L \mathcal{M}(\mathcal{F}_\ell, d_\ell, 2\delta)
    \le M_{\mathrm{flat}}
    \le \prod_{\ell=1}^L M_\ell.
    \label{eq:ch17-flat-product}
  \end{equation}
  \item \emph{Hierarchical quotient sum:} Along~\eqref{eq:ch17-quotient-chain}, the local descriptor count satisfies
  \begin{equation}
    M_{\mathrm{hier}}^{\mathrm{chain}}
    = M_1 + \sum_{\ell=2}^L |S_{\ell-1}|\,M_\ell
    \le M_1 + S_{\max}\sum_{\ell=2}^L M_\ell
    \le S_{\max}\sum_{\ell=1}^L M_\ell.
    \label{eq:ch17-chain-sum}
  \end{equation}
  \item \emph{Label-bundle spectral cutoff:} In a tree-like Data-DAG with $V_y \le V_{r_0}$ and $\varepsilon < \lambda_{r+1} - \lambda_r$ for $r_0 \le r < R$ (Theorems~\ref{thm:10-4-dag}\textup{(2)} and~\ref{thm:10-5-bundling}\textup{(2)}), $\mathcal{Q}_r y = 0$ for all $r > r_0$, capping $r_{\mathrm{low}}, r_{\mathrm{out}} \le \dim V_{r_0}$ independently of $R \ge r_0$.
\end{enumerate}
\end{theorem}

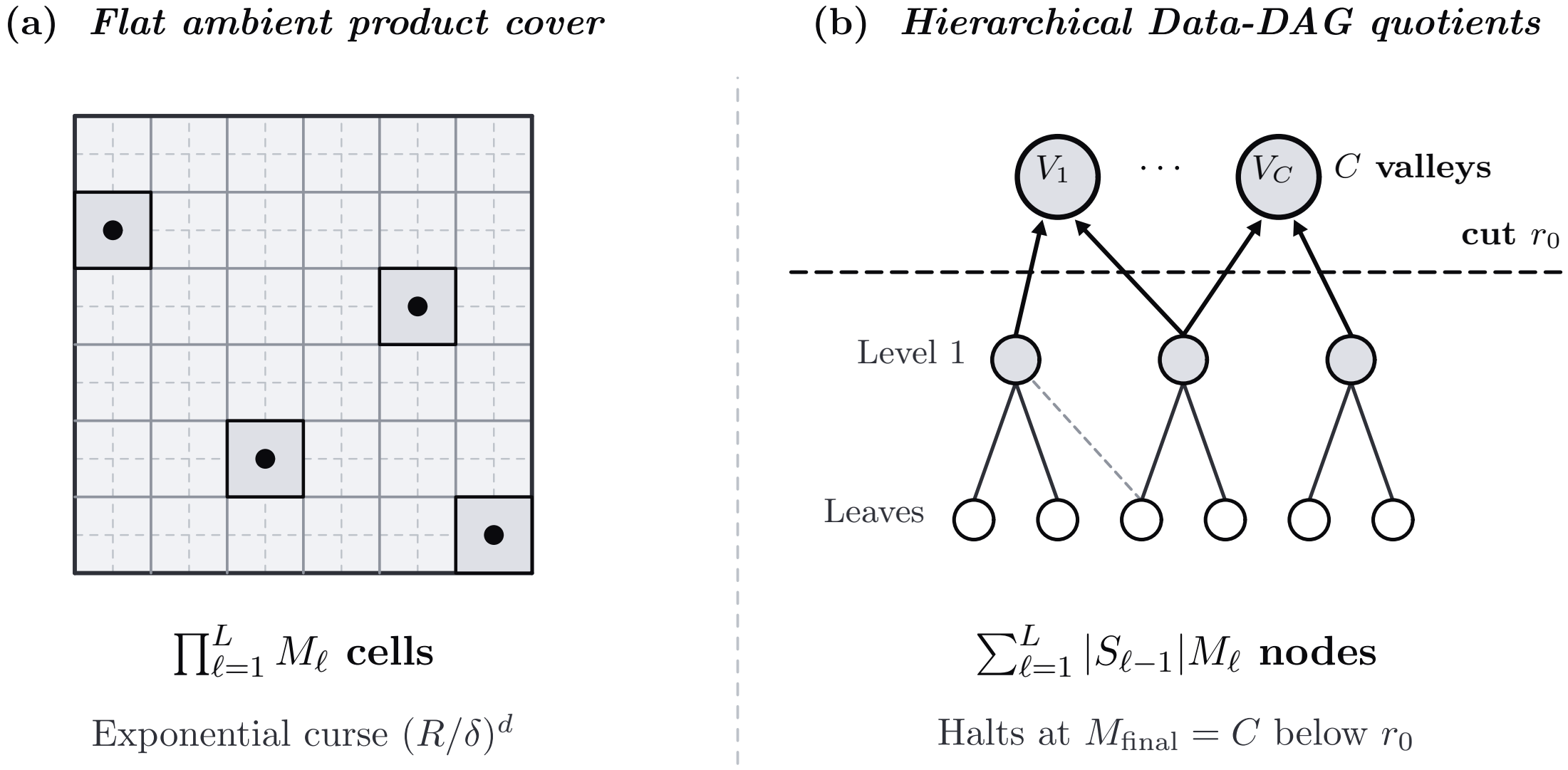
\begin{figure}[ht]
\centering
\resizebox{\textwidth}{!}{\input{figures/fig26_hierarchical_quotient_collapse.tex}}
\caption{Product-to-sum quotient collapse (Theorem~\ref{thm:ch17-hierarchical-quotient-collapse}): \textbf{(a)}~a flat ambient product cover explodes combinatorially as $\prod_{\ell=1}^L M_\ell$ (ambient scaling $(R/\delta)^d$); \textbf{(b)}~a tree-like Data-DAG routes through additive local quotients $\sum_{\ell=1}^L |S_{\ell-1}| M_\ell$ and terminates at $M_{\mathrm{final}} = C$ macro-valleys below the spectral cut $r_0$.}
\label{fig:ch17-hierarchical-quotient-collapse}
\end{figure}

On finite alphabets $\widehat{\mathcal{F}}_\ell$ at $\delta < 1$, part~\textup{(1)} attains $M_{\mathrm{flat}} = \prod_{\ell=1}^L M_\ell$ with $\mathcal{N}(\prod_\ell \mathcal{F}_\ell, d_2, \delta) \ge M_{\mathrm{flat}}$. On Euclidean factor balls $\mathcal{F}_\ell = B_2^{r_\ell}(R_\ell)$ ($R_\ell > 0$), bound~\eqref{eq:ch17-flat-product} gives $\prod_{\ell=1}^L (R_\ell/\delta)^{r_\ell} \le M_{\mathrm{flat}} \le \prod_{\ell=1}^L (1 + 2R_\ell/\delta)^{r_\ell}$, whereas bound~\eqref{eq:ch17-chain-sum} gives $M_{\mathrm{hier}}^{\mathrm{chain}} \le S_{\max}\,L\,(1 + 2R/\delta)^{r_{\max}}$ for $R := \max_\ell R_\ell$ and $r_{\max} := \max_\ell r_\ell$. Figure~\ref{fig:ch17-hierarchical-quotient-collapse} contrasts the flat product cover against the staged Data-DAG quotient hierarchy below the spectral cut $r_0$.

\paragraph{Serial Stage-1 $\to$ Stage-2 network setup and transfer envelopes.}
Consider a stopped depth-$L$ predictor $f_{\theta_\tau}(x) = W_{\mathrm{out}}(\tau)\tilde{h}_L(x) + b_{\mathrm{out}}(\tau)$ whose hidden stack $\tilde{h}_L = g_L \circ \cdots \circ g_1$ acts on $x = x_\parallel + x_\perp \in U_{\mathrm{low}} \oplus U_{\mathrm{low}}^\perp$. Embed each quotient space isometrically via $q_\ell : X^{(\ell-1)} \to X^{(\ell)} \subseteq \mathbb{R}^{m_\ell}$ so that $h_L^*(x_\parallel) := q_L \circ \cdots \circ q_1(x_\parallel)$ is constant on each macro-valley $V_c$. Set $z_0(x_\parallel) := x_\parallel$, $z_\ell(x_\parallel) := q_\ell(z_{\ell-1}(x_\parallel))$, stagewise quotient defects $d_\ell(x) := g_\ell(z_{\ell-1}(x_\parallel)) - q_\ell(z_{\ell-1}(x_\parallel))$ ($\ell \ge 2$), $d_1(x) := g_1(x_\parallel + \mu_{\perp,y(x)}) - q_1(x_\parallel)$, and $\varepsilon_{\mathrm{leak},\ell}(x) := \|d_\ell(x)\|_2$.

Write downstream suffixes $G_{\ell+1:L} := g_L \circ \cdots \circ g_{\ell+1}$ ($G_{L+1:L} := \mathrm{id}$), and let $\Gamma_{\ell \to L} \ge 0$ ($\Gamma_{L \to L} := 1$) satisfy $\|G_{\ell+1:L}(g_\ell(z_{\ell-1})) - G_{\ell+1:L}(q_\ell(z_{\ell-1}))\|_2 \le \Gamma_{\ell \to L}\,\varepsilon_{\mathrm{leak},\ell}(x)$ in uniform width or width-normalized norms $m_\ell^{-1/2}\|\cdot\|_2$. Set $\mathcal{E}_{\mathrm{intra},c}^{\mathrm{feat}}(\tilde{h}_L; v) := \mathbb{E}_{\pi_c}[\|\tilde{h}_L(x) - v\|_2^2]$, $\bar{h}_c^\pi := \mathbb{E}_{\pi_c}[\tilde{h}_L]$, and $\hat{h}_c^\mu := \mathbb{E}_{\mu_c}[\tilde{h}_L]$. On Ratchet-aligned stages satisfying Proposition~\ref{prop:ch16-wall2-eintra}'s $2 \times 2$ anisotropic filter with $0 \le c_{\mathrm{trans}} < \lambda_{\mathrm{coh}}$, set $\Gamma_{\perp,1\to L} := c_{\mathrm{trans}}^{L-1}\hat{c}_{\mathrm{trans},1}$ when $\eta_{\mathrm{c},1} = \eta_{\mathrm{c}} = 0$, and otherwise (for $a > c_{\mathrm{trans}}$ or $b\,\eta_{\mathrm{c}} > 0$)
\[
  \Gamma_{\perp,1\to L} \;:=\; c_{\mathrm{trans}}^{L-1}\hat{c}_{\mathrm{trans},1} + \Bigl(1 + \frac{b^2}{(\lambda_+^{\mathrm{Per}} - c_{\mathrm{trans}})^2}\Bigr)^{\!1/2}(\lambda_+^{\mathrm{Per}})^{L-1}\Bigl(\eta_{\mathrm{c},1} + \frac{\eta_{\mathrm{c}}\hat{c}_{\mathrm{trans},1}}{\lambda_+^{\mathrm{Per}} - c_{\mathrm{trans}}}\Bigr).
\]

\begin{lemma}[Serial Ambient-Plus-Quotient Error Telescope]
\label{lem:ch17-quotient-telescope}
Under the serial Stage-1 $\to$ Stage-2 setup above, for every macro-valley $c \in [C]$, when Stage~1 receives projected inputs $x_\parallel + \mu_{\perp,c}$,
\begin{equation}
  \begin{aligned}
    \bigl(\mathcal{E}_{\mathrm{intra},c}^{\mathrm{feat}}(\tilde{h}_L;\,\bar{h}_c^\pi)\bigr)^{\!1/2}
    &\;\le\; \sum_{\ell=1}^L \Gamma_{\ell \to L}\,\|\varepsilon_{\mathrm{leak},\ell}\|_{L^2(\pi_c)}, \\
    \bigl(\mathcal{E}_{\mathrm{intra},c}^{\mathrm{feat}}(\tilde{h}_L;\,\hat{h}_c^\mu)\bigr)^{\!1/2}
    &\;\le\; \sum_{\ell=1}^L \Gamma_{\ell \to L}\bigl(\|\varepsilon_{\mathrm{leak},\ell}\|_{L^2(\pi_c)} + \|\varepsilon_{\mathrm{leak},\ell}\|_{L^2(\mu_c)}\bigr),
  \end{aligned}
  \label{eq:ch17-quotient-telescope}
\end{equation}
vanishing identically when $\varepsilon_{\mathrm{leak},\ell} \equiv 0$ for all $\ell \in [L]$. On full ambient inputs $x = x_\parallel + x_\perp$ in width-normalized norms, the triangle inequality adds $\Gamma_{\perp,1\to L}\bigl(\|x_\perp - \mu_{\perp,c}\|_{L^2(\pi_c)} + \|x_\perp - \mu_{\perp,c}\|_{L^2(\mu_c)}\bigr)$ to the second bound of~\eqref{eq:ch17-quotient-telescope}. Moreover, for Ratchet-aligned stages with $0 \le c_{\mathrm{trans}} < \lambda_{\mathrm{coh}}$, transverse defects $Q_\ell^\top d_\ell(x) = 0$, and $a > c_{\mathrm{trans}}$ or $b\,\eta_{\mathrm{c}} > 0$ when $\eta_{\mathrm{c}} > 0$,
\begin{equation}
  \begin{aligned}
    \frac{\Gamma_{\ell \to L}}{\lambda_{\mathrm{coh}}^{L-\ell}}
    &\;\le\; \Bigl(\frac{c_{\mathrm{trans}}}{\lambda_{\mathrm{coh}}}\Bigr)^{\!L-\ell}
      + (C_{\mathrm{coup}} - 1)\Bigl(\frac{\lambda_+^{\mathrm{Per}}}{\lambda_{\mathrm{coh}}}\Bigr)^{\!L-\ell}, \\
    C_{\mathrm{coup}} &\;:=\; 1 + \frac{\eta_{\mathrm{c}}}{\lambda_+^{\mathrm{Per}} - c_{\mathrm{trans}}}\Bigl(1 + \frac{b}{\lambda_+^{\mathrm{Per}} - c_{\mathrm{trans}}}\Bigr).
  \end{aligned}
  \label{eq:ch17-exact-ccoup}
\end{equation}
\end{lemma}

Summing~\eqref{eq:ch17-exact-ccoup} over $\ell = 1, \dots, L$ yields
\[
  \sum_{\ell=1}^L \frac{\Gamma_{\ell \to L}}{\lambda_{\mathrm{coh}}^{L-\ell}}
  \;\le\;
  \begin{cases}
    \bigl(1 - c_{\mathrm{trans}}/\lambda_{\mathrm{coh}}\bigr)^{-1}
      + (C_{\mathrm{coup}} - 1)\,L\,\bigl(\lambda_+^{\mathrm{Per}}/\lambda_{\mathrm{coh}}\bigr)^{L-1}, & \lambda_+^{\mathrm{Per}} \ge \lambda_{\mathrm{coh}}, \\[3pt]
    \bigl(1 - c_{\mathrm{trans}}/\lambda_{\mathrm{coh}}\bigr)^{-1}
      + (C_{\mathrm{coup}} - 1)\bigl(1 - \lambda_+^{\mathrm{Per}}/\lambda_{\mathrm{coh}}\bigr)^{-1}, & \lambda_+^{\mathrm{Per}} < \lambda_{\mathrm{coh}},
  \end{cases}
\]
reducing to $\bigl(1 - c_{\mathrm{trans}}/\lambda_{\mathrm{coh}}\bigr)^{-1}$ uniformly in $L$ when $\eta_{\mathrm{c}} = 0$ ($C_{\mathrm{coup}} = 1$). Uniform plain stacks ($\lambda_{\mathrm{coh}} \le a \le \lambda_+^{\mathrm{Per}}$) enter the first branch across $2 \le L \le L_{\max}$, while residual skip stacks ($\alpha_{\mathrm{skip},\ell} > 0$) can enter the second branch. Because synthetic states $q_\ell(z_{\ell-1}(x_\parallel))$ need not lie in an empirical active window,~\eqref{eq:ch17-exact-ccoup} and $\Gamma_{\perp,1\to L}$ evaluate globally under $M_{\mathrm{wc}}$ ($\eta_{\mathrm{c}} = c_{\mathrm{trans}}$), sharpening to $\eta_{\mathrm{c},0}$ on $E_{\mathrm{bulk}}^{\mathrm{pt}} \times E_{\mathrm{bulk}}^{\mathrm{pt}}$ with $L^2(\pi)$-Markov tail closure from Lemma~\ref{lem:ch16-l2-markov-bulk-tail}.

\paragraph{Terminal readout alignment and ambient-variance allocation.}
On the uncut $C$-fiber partition $\{V_c\}_{c=1}^C$ ($M_{\mathrm{final}} = C$, $\mathcal{E}_{\mu_c}(\hat{f}_c^{\mu,\mathrm{bulk}}) \equiv 0$), adopt Proposition~\ref{prop:ch16-snr-bridge}'s readout conditions: full-rank $V_{\mathrm{out}}$ and $H_{L,\mathrm{coh}}(\tau)$, $\rho_{\mathrm{align},VH}(\tau) > 0$, $B_C^\top B_C \succeq c_{\mathrm{head}}\|B_C\|_F^2 I_{r_{\mathrm{out}}}$ ($c_{\mathrm{head}} > 0$, $r_{\mathrm{out}} = C - 1$), and $c_{\mathrm{marg}}\|P_C W_{\mathrm{out}}(\tau) H_{L,\mathrm{coh}}(\tau)\|_F^2 \le (\gamma_{\mathrm{tr}}^{\mathrm{bulk}} - \gamma_{\mathrm{test}})^2$ ($c_{\mathrm{marg}} > 0$). Put $\Delta_{\mathrm{val}} := \theta_{\mathrm{split}}(\gamma_{\mathrm{tr}}^{\mathrm{bulk}} - \gamma_{\mathrm{test}})$ for $\theta_{\mathrm{split}} \in (0, 1]$ ($\theta_{\mathrm{split}} = 1$ at $M_{\mathrm{final}} = C$), $\bar{g}_{L,\mathrm{coh}}(\tau) := m_L^{-1}\tr G_{L,\mathrm{coh}}(\tau)$, and
\[
  \mathcal{E}_{\mathrm{intra}}^{\mathrm{feat,bulk}}(\tau)
  \;:=\;
  \sum_{c=1}^C \pi_{\mathrm{val}}(c)\,\mathbb{E}_{x\sim\pi_c}\!\bigl[\mathbf{1}_{E_{\mathrm{bulk},c}^{\mathrm{pt}}}(x)\,\|\tilde{h}_L(x) - \hat{h}_c^{\mu,\mathrm{bulk}}\|_2^2\bigr],
\]
\[
  \|\varepsilon_{\mathrm{leak},\ell}\|_{\mathrm{mix}}
  \;:=\;
  \Biggl(\sum_{c=1}^C \pi_{\mathrm{val}}(c)\bigl(\|\varepsilon_{\mathrm{leak},\ell}\|_{L^2(\pi_c)} + \|\varepsilon_{\mathrm{leak},\ell}\|_{L^2(\mu_c)}\bigr)^2\Biggr)^{\!1/2}.
\]
Set $c_{\mathrm{bulk}} := 2$ on strict subsets $E_{\mathrm{bulk}}^{\mathrm{pt}} \subsetneq \mathbb{R}^d$ and $c_{\mathrm{bulk}} := 1$ when $E_{\mathrm{bulk}}^{\mathrm{pt}} = \mathbb{R}^d$. At failure budget $\delta_{\mathrm{data}}$, a standalone $2$-event split at $N \ge \lceil\frac{12}{\pi_{\min,\pi}}\log\frac{12 C}{5\delta_{\mathrm{data}}}\rceil$ gives $\delta_{\perp,\mathrm{mix},\mathrm{s2}}^2 := (2 + \frac{48}{\delta_{\mathrm{data}}})\sigma_{\perp,\pi}^2$, while reusing Stage~1's $6$-event split at $N \ge N_{\min}^{\mathrm{macro}}$ of~\eqref{eq:ch17-cylindrical-sample} gives $\delta_{\perp,\mathrm{mix},\mathrm{s2}}^2 := 2\delta_{\perp,\mathrm{mix}}^2 = (2 + \frac{80}{\delta_{\mathrm{data}}})\sigma_{\perp,\pi}^2$.

\begin{theorem}[Terminal Macro-Valley Enclosure and Serial Stage~1 $\to$ Stage~2 Risk]
\label{thm:ch17-terminal-macro-valley-enclosure}
Under the terminal readout setup above, assume bulk valley means obey $\gamma_{\mathrm{margin}}(\hat{f}_c^{\mu,\mathrm{bulk}}, c) \ge \gamma_{\mathrm{tr}}^{\mathrm{bulk}} > \gamma_{\mathrm{test}}$ on every class with $\mu_{\omega,c}(E_{\mathrm{bulk},c}^{\mathrm{pt}}) \ge \frac{1}{2}$. Then:
\begin{enumerate}[label=\textup{(\arabic*)},leftmargin=2.2em,itemsep=2pt]
  \item \emph{Terminal $M_{\mathrm{final}} = C$ enclosure:} If
  \begin{equation}
    N \ge \Bigl\lceil\frac{12}{\pi_{\min,\pi}}\log\!\Bigl(\frac{2 C}{\delta_{\mathrm{data}}}\Bigr)\Bigr\rceil,
    \label{eq:ch17-terminal-c-sample}
  \end{equation}
  then $\mu_\omega(V_c) \in [\frac{1}{2}, \frac{3}{2}]\pi_{\mathrm{val}}(c)$ ($\forall c \in [C]$) holds with probability $\ge 1 - \delta_{\mathrm{data}}$; on this event, $\mathcal{E}_{\mathrm{intra}}^{\mathrm{feat,bulk}}(\tau) \le \delta_{\mathrm{quot}}^2$ gives
  \begin{equation}
    \begin{aligned}
      \mathcal{R}_{\pi,\gamma_{\mathrm{test}}}(f_{\theta_\tau})
      &\le \mathbb{P}_{x\sim\pi}\bigl((E_{\mathrm{bulk}}^{\mathrm{pt}})^c\bigr)
        + 2\sum_{c=1}^C \pi_{\mathrm{val}}(c)\,\mu_{\omega,c}\bigl((E_{\mathrm{bulk},c}^{\mathrm{pt}})^c\bigr) \\
      &\qquad + \frac{2\,\delta_{\mathrm{quot}}^2}{\theta_{\mathrm{split}}^2\,\rho_{\mathrm{align}}^{\mathrm{eff}}(\tau)\,\tr G_{L,\mathrm{coh}}(\tau)}.
    \end{aligned}
    \label{eq:ch17-terminal-c-risk}
  \end{equation}
  \item \emph{Serial Stage-1 $\to$ Stage-2 risk:} Under either allocation above, with probability $\ge 1 - \delta_{\mathrm{data}}$ over $\Omega_{\mathrm{data}}$,
  \begin{equation}
    \begin{aligned}
      \mathcal{R}_{\pi,\gamma_{\mathrm{test}}}(f_{\theta_\tau})
      &\le \mathbb{P}_{x\sim\pi}\bigl((E_{\mathrm{bulk}}^{\mathrm{pt}})^c\bigr)
        + 2\sum_{c=1}^C \pi_{\mathrm{val}}(c)\,\mu_{\omega,c}\bigl((E_{\mathrm{bulk},c}^{\mathrm{pt}})^c\bigr) \\
      &\qquad + \frac{4}{\theta_{\mathrm{split}}^2\,\rho_{\mathrm{align}}^{\mathrm{eff}}(\tau)\,\bar{g}_{L,\mathrm{coh}}(\tau)}
        \Biggl[\Gamma_{\perp,1\to L}^2\,\delta_{\perp,\mathrm{mix},\mathrm{s2}}^2 \\
      &\qquad + c_{\mathrm{bulk}}\Bigl(\sum_{\ell=1}^L \Gamma_{\ell \to L}\,\|\varepsilon_{\mathrm{leak},\ell}\|_{\mathrm{mix}}\Bigr)^{\!2}\Biggr].
    \end{aligned}
    \label{eq:ch17-serial-stage12-risk}
  \end{equation}
\end{enumerate}
\end{theorem}

Part~\textup{(1)} follows from Theorem~\ref{thm:ch10-unseen-test-generalization} and Proposition~\ref{prop:ch16-snr-bridge}, and part~\textup{(2)} composes~\eqref{eq:ch17-terminal-c-risk} with Lemma~\ref{lem:ch17-quotient-telescope}. For balanced classes ($\pi_{\min,\pi} = 1/C$), threshold~\eqref{eq:ch17-terminal-c-sample} evaluates to $\lceil 12 C\log(2 C/\delta_{\mathrm{data}})\rceil$, recovering Neural-Collapse simplex geometry~\cite{arXiv:2008.08186} inside Ratchet Enclosure: once a deep representation folds every class fiber $V_c$ within $\delta_{\mathrm{quot}}$ of its class prototype, the terminal count equals $M_{\mathrm{final}} = C$ regardless of $d$ or $r_{\mathrm{factor}}$.

\paragraph{Stagewise spectral exposure and the binary XOR-tree boundary.}
Theorem~\ref{thm:ch17-terminal-macro-valley-enclosure} encloses unseen test risk once a deep representation compresses stagewise quotient leakage below $\delta_{\mathrm{quot}}$. Theorem~\ref{thm:ch17-hierarchical-quotient-collapse} reduces compositional covering complexity from $\prod_{\ell=1}^L M_\ell$ to the additive sum $\sum_{\ell=1}^L |S_{\ell-1}| M_\ell$, and Theorem~\ref{thm:ch17-xor-tree-staircase-boundary} sharply separates combinatorial quotient cardinality from stagewise spectral exposure. Consider a complete binary tree of depth $L$ over $d = 2^L$ Boolean inputs whose internal gates each compute $2$-bit XOR, $q_{\mathrm{XOR}}(a, b) = ab \in \{\pm 1\}$. Every gate has only $4$ local input states and the whole tree totals $4(d - 1)$ table entries, yet their composition is global $d$-bit parity $y(x) = \prod_{i=1}^d x_i$, which erases all first- and second-order contrasts ($X_{\mathrm{val}} = 0$ and $\Delta\Sigma_{\mathrm{val}} = 0$ for $L \ge 2$) and places $100\%$ of its energy in the top Hamming-Laplacian shell ($D_{\mathrm{Lap}}(y) = 1$), leaving local gradients nothing to grip. Conversely, whenever a hierarchical Data-DAG satisfies \emph{stagewise low-order exposure} (Theorem~\ref{thm:10-5-bundling}\textup{(2)})---so that after each coarser stage quenches exponentially under cross-entropy, the next finer stage exposes a nonzero first- or second-order contrast---gradient descent folds the hierarchy autonomously in $(d, 2^P)$-free polynomial samples.

\begin{theorem}[Binary XOR-Tree Impossibility vs.\ Staircase Exposure Boundary for Autonomous Quotient Discovery]
\label{thm:ch17-xor-tree-staircase-boundary}
\textbf{[Unconditional Identity / Conditional Regime Dynamics]}\enspace
Within Definition~\ref{def:ch17-hierarchical-quotient}, polynomial-time autonomous quotient discovery separates along stagewise low-order Data-Laplacian exposure:
\begin{enumerate}[label=\textup{(\arabic*)},leftmargin=2.2em,itemsep=3pt]
  \item \emph{Binary XOR-tree impossibility inside Definition~\ref{def:ch17-hierarchical-quotient}:}
  Let $d = 2^L$ ($L \ge 2$) on $X = \{\pm 1\}^d$ under $\pi = \mathrm{Unif}(\{\pm 1\}^d)$, and let $T_{\mathrm{XOR}}$ be the complete binary tree of depth $L$ whose $n_\ell := 2^{L-\ell}$ internal binary XOR gates at parallel tree level $\ell \in [L]$ apply $2$-bit parity $q_{\mathrm{XOR}}(a, b) = ab \in \{\pm 1\}$. Each gate has $M_\ell^{\mathrm{node}} = 4$ local input states, so the total local table size across all $L$ levels is linear in $d$ and strictly below the flat truth table $2^d$:
  \[
    \sum_{\ell=1}^L n_\ell\,M_\ell^{\mathrm{node}}
    \;=\; \sum_{\ell=1}^L 2^{L-\ell}\cdot 4
    \;=\; 4(2^L - 1)
    \;=\; 4(d - 1)
    \;<\; 2^d.
  \]
  Leaf-by-leaf sequential serialization in Definition~\ref{def:ch17-hierarchical-quotient} likewise has linear descriptor count $M_{\mathrm{hier}}^{\mathrm{chain}} = 2 + 4(d - 1) = 4d - 2 < 2^d$ (Theorem~\ref{thm:ch17-hierarchical-quotient-collapse}\textup{(2)}).
  Yet level-$\ell$ gates compute disjoint $2^\ell$-bit parities that leak past every coarse shell cut $r_0 < 2^\ell$, while the composed root label $y(x) = \prod_{i=1}^d x_i$ violates Theorem~\ref{thm:10-5-bundling}\textup{(2)}'s coarse-shell containment and leaks $100\%$ of its energy into the top Hamming-Laplacian shell (Theorem~\ref{thm:10-5-bundling}\textup{(3)} and Proposition~\ref{prop:ch17-parity-witness}, $D_{\mathrm{Lap}}(y) = 1$). At the root, both first- and second-order class contrasts vanish ($X_{\mathrm{val}}(\pi) = 0$ and $\Delta\Sigma_{\mathrm{val}}(\pi) = 0$ for $L \ge 2$), and every embedded depth-$r$ XOR subtree ($k = 2^r \le d$, with $X_{\mathrm{val}} = 0$ for $1 \le r \le L$ and $\Delta\Sigma_{\mathrm{val}} = 0$ for $2 \le r \le L$) triggers the $\binom{d}{k}$ adaptive correlation-probe barrier of Lemma~\ref{lem:ch17-subset-enumeration-barrier}. Linear local quotient cardinality $O(d)$ alone therefore cannot guarantee polynomial-time autonomous learning.
  \item \emph{Two-stage staircase low-order exposure sufficiency:}
  Conversely, consider a two-stage coarse-plus-multimodal-fine staircase Data-DAG satisfying Theorem~\ref{thm:10-4-dag}\textup{(2)}'s sub-gap shell separation and Theorem~\ref{thm:10-5-bundling}\textup{(2)}'s low-order shell exposure. Its first-order exposed coarse stage carries non-degenerate centroid contrast $\sigma_{\min}(X_{\mathrm{val},C}) > 0$ across $C \ge 2$ macro-classes, followed on an orthogonal fine subspace $\mathcal{U}_F = \mathrm{col}(U_F) \perp \mathrm{col}(X_{\mathrm{val},C})$ ($1 \le P \le d$, orthonormal frame $U_F \in \mathbb{R}^{d \times P}$, $U_F^\top U_F = I_P$) by a zero-centroid $2^P$-pocket local quotient ($X_{\mathrm{val},F} = 0$) with signal-frame covariance contrast $U_F^\top\Delta\Sigma_{\mathrm{val},F}\,U_F = (R_U^2/P) I_P \succ 0$. Once Era-$1$ training opens coarse margin $\gamma_C \ge \log\bigl(4(C - 1)\max(1, B_{\mathrm{back}})/q_{F,\min}\bigr)$, Bregman self-quenching bounds the scalar coarse residual mass by $q_C = 1 - p_{y,C} \le (C - 1)e^{-\gamma_C}$ (and $\|r_C\|_2 \le \sqrt{2}(C - 1)e^{-\gamma_C}$; Theorem~\ref{thm:ch10-bregman-margin-loss}\textup{(3)} and Proposition~\ref{prop:ch13-exponential-vs-quadratic}\textup{(2)}), suppressing coarse backflow below the fine second-jet drive. Main Theorem~II's data-blind Rademacher $2$-jet folding (Theorem~\ref{thm:ch15-multimodal-power-folding}\textup{(2)--(3)}) and Main Theorem~I's doubly shear-invariant unfrozen Ratchet (Theorem~\ref{thm:ch15-unfrozen-euler-ratchet}\textup{(2)}) then discharge the two-stage quotient hierarchy ($M_{\mathrm{flat}} \ge 2^P \to M_{\mathrm{final}} = C$) and Theorem~\ref{thm:ch17-terminal-macro-valley-enclosure}'s unseen test-risk bound (Corollary~\ref{cor:ch16-multimodal-folding-enclosure}) with $(d, 2^P)$-free step-$0$ batch threshold $N_{\mathrm{step}} = O(P(1 + \rho^2/R_U^2))$ and $2^P$-free total streaming complexity $N_{\mathrm{tot}} = T_{\mathrm{amp}} N_{\mathrm{step}}$ across $T_{\mathrm{amp}} = O(\gamma^{-1}(\log(d/P) + 1))$ amplification steps.
\end{enumerate}
\end{theorem}

\begin{remark}[Single-Block, Staircase, and General DAG Scope]
\label{rem:ch17-single-block-vs-multistage}
Theorem~\ref{thm:ch17-xor-tree-staircase-boundary} replaces heuristic speculation about deep feature discovery with an exact algebraic dichotomy. First-order valley-contrast tasks ($\sigma_{\min}(X_{\mathrm{val}}(\pi)) > 0$, Theorem~\ref{thm:ch17-cylindrical-collapse}) and two-stage coarse-plus-multimodal-fine staircase hierarchies ($\sigma_{\min}(X_{\mathrm{val},C}) > 0$ and $U_F^\top\Delta\Sigma_{\mathrm{val},F}\,U_F \succ 0$, Corollary~\ref{cor:ch16-multimodal-folding-enclosure} and Theorem~\ref{thm:ch17-xor-tree-staircase-boundary}\textup{(2)}) close from data-blind Rademacher initialization with $2^P$-free polynomial sample and $O(\gamma^{-1}(\log(d/P) + 1))$ step complexity. Deeper stagewise-exposed hierarchies ($L \ge 3$) enter Theorem~\ref{thm:ch17-terminal-macro-valley-enclosure} inductively once stagewise quotient leaks $\varepsilon_{\mathrm{leak},\ell}$ are discharged, whereas unexposed parity circuits whose stages hide all first- and second-order moments ($X_{\mathrm{val}} = 0$ and $\Delta\Sigma_{\mathrm{val}} = 0$, Theorem~\ref{thm:ch17-xor-tree-staircase-boundary}\textup{(1)}) remain obstructed even at $O(d)$ local table size.
\end{remark}

%% file: figures/fig26_hierarchical_quotient_collapse.tex
\begingroup
\linespread{1.0}\selectfont\normalfont\normalsize
\setlength{\unitlength}{1pt}%
\setlength{\parindent}{0pt}%
\definecolor{ink}{rgb}{0.04,0.04,0.05}%
\definecolor{slate}{rgb}{0.18,0.19,0.22}%
\definecolor{muted}{rgb}{0.24,0.25,0.28}%
\providecommand{\partsc}[1]{}\renewcommand{\partsc}[1]{{\small\color{slate}P{\scriptsize\kern0.05em A\kern0.05em R\kern0.05em T}~#1}}%
\providecommand{\partch}[1]{}\renewcommand{\partch}[1]{{\scalebox{0.90}{\small\itshape\color{slate} #1}}}%
\providecommand{\partnm}[1]{}\renewcommand{\partnm}[1]{{\small\bfseries\color{ink} #1}}%
\providecommand{\ptitle}[2]{}\renewcommand{\ptitle}[2]{{\small\textbf{(#1)}\ \textit{#2}}}%
\providecommand{\flbl}[1]{}\renewcommand{\flbl}[1]{{\small #1}}%
\providecommand{\fbf}[1]{}\renewcommand{\fbf}[1]{{\small\bfseries #1}}%
\providecommand{\fit}[1]{}\renewcommand{\fit}[1]{{\scalebox{0.90}{\small\itshape\color{slate} #1}}}%
\providecommand{\axlbl}[1]{}\renewcommand{\axlbl}[1]{{\footnotesize\color{slate} #1}}%
\providecommand{\fsm}[1]{}\renewcommand{\fsm}[1]{{\footnotesize #1}}%
\providecommand{\fsmbf}[1]{}\renewcommand{\fsmbf}[1]{{\footnotesize\bfseries #1}}%
\vbox to 224.00bp{\hbox to 456.00bp{\color{ink}%
  \begin{picture}(456.00,224.00)(0,0)%
    \put(0,0){\includegraphics[width=456.00bp,height=224.00bp]{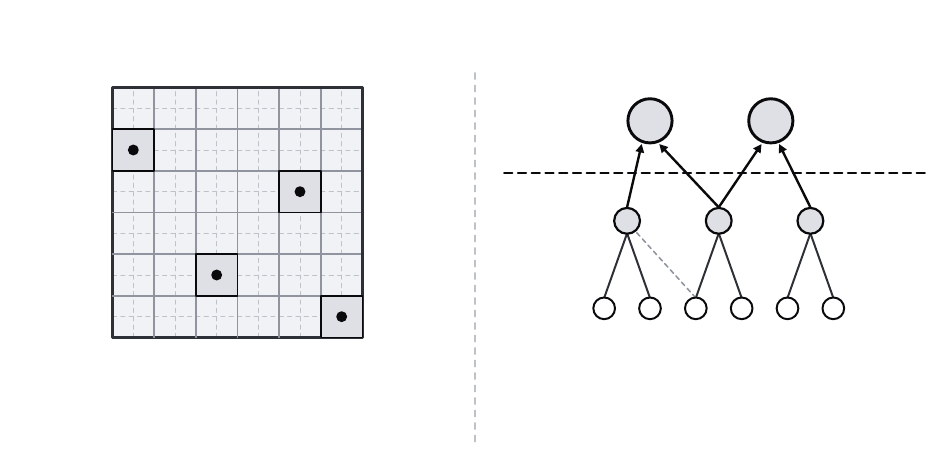}}%
    \put(8.00,204.00){\parbox{212.00bp}{\centering {\small\bfseries (a)\ \ {\itshape Flat ambient product cover}}}}
    \put(14.00,39.00){\parbox{200.00bp}{\centering {\normalsize\bfseries $\prod_{\ell=1}^L M_\ell$ cells}}}
    \put(14.00,17.00){\parbox{200.00bp}{\centering {\small\color{slate}Exponential curse $(R/\delta)^d$}}}
    \put(236.00,204.00){\parbox{216.00bp}{\centering {\small\bfseries (b)\ \ {\itshape Hierarchical Data-DAG quotients}}}}
    \put(236.00,76.00){\parbox{42.00bp}{\raggedleft {\footnotesize\color{slate}Leaves}}}
    \put(237.00,118.00){\parbox{52.00bp}{\raggedleft {\footnotesize\color{slate}Level 1}}}
    \put(402.00,148.50){\parbox{44.00bp}{\raggedleft {\footnotesize\bfseries cut $r_0$}}}
    \put(302.00,166.00){\parbox{20.00bp}{\centering {\footnotesize\bfseries $V_1$}}}
    \put(329.00,166.00){\parbox{24.00bp}{\centering {\small\bfseries $\cdots$}}}
    \put(360.00,166.00){\parbox{20.00bp}{\centering {\footnotesize\bfseries $V_C$}}}
    \put(386.00,166.00){\parbox{62.00bp}{\raggedright {\footnotesize\bfseries $C$ valleys}}}
    \put(239.00,39.00){\parbox{210.00bp}{\centering {\normalsize\bfseries $\sum_{\ell=1}^L |S_{\ell-1}| M_\ell$ nodes}}}
    \put(237.00,17.00){\parbox{214.00bp}{\centering {\small\color{slate}Halts at $M_{\mathrm{final}} = C$ below $r_0$}}}%
  \end{picture}\hss}\vss}%
\endgroup

%% file: chapters/ch16b_dimensional_collapse/s03_spectral_search_collapse.tex
\subsection{Stage~3: Sequential Spectral Locking}
\label{sec:ch17-stage3-spectral}

Stages~1 and~2 constrain representation and test-transfer complexity once $U_{\mathrm{low}}$ and discrete hierarchical quotients are aligned. Yet a third curse of dimensionality threatens \emph{optimization itself}. Even when an unknown task depends on only $r_{\mathrm{out}} \ll d$ output contrast directions $U_{\mathrm{task}} := \mathrm{col}(X_{\mathrm{val}}(\pi)) \subseteq U_{\mathrm{low}}$ ($r_{\mathrm{out}} := r_{\mathrm{contrast}} = C - 1 = r_{\mathrm{task}}$), there are $\binom{d}{r_{\mathrm{out}}} \ge (d/r_{\mathrm{out}})^{r_{\mathrm{out}}}$ candidate coordinate subsets. Any blind search that probes subsets one by one faces exponential combinatorial cost before locating the true task span.

Finite-step cross-entropy SGD escapes this combinatorial wall without enumerating subspaces or querying a single graph weight $W_{ij}$. Three mechanisms from Chapters~\ref{sec:hyperbolic-coupled-chapter}, \ref{sec:hinge-optimize}, and~\ref{sec:antilazy-ratchet-metric} interlock. First, by Theorem~\ref{thm:hinge-master}, the Cross-Hessian Hinge $M = \nabla_{\theta x}^2\mathcal{L}|_{y\text{ fixed}}$ transmits valley geometry into parameter gradients automatically, while the exact general-$(N, C)$ shear identity~\eqref{eq:general-nc-three-way-shear} injects $U_{\mathrm{task}} = \mathrm{col}(X_{\mathrm{val}})$ directly into $\Delta A_1(0)$ in one gradient average. Second, under $C$-way cross-entropy, Proposition~\ref{prop:ch13-exponential-vs-quadratic}\textup{(2)} quenches every resolved coarse mode exponentially as $(C - 1)e^{-\gamma}$ while leaving dormant kernel fibers $\ker J(\theta_t)$ strictly invariant. Unlike quadratic loss, whose unbounded restoring derivative $M - 1$ breaks the lock, cross-entropy seals resolved modes irreversibly. Third, unregularized deterministic epoch-partition CE-SGD (Theorem~\ref{thm:ch10-autonomous-m2-cesgd}) closes all $2 \le L \le L_{\max}$ stages from $t = 0$ to $\tau_{\mathrm{ep}}$ with bounded Phase-II drifts and zero $\binom{d}{r_{\mathrm{out}}}$ factor.

\paragraph{Combinatorial subset-enumeration baseline.}
Fix ambient dimension $d \ge 3$, class count $C \ge 2$ ($r_{\mathrm{out}} = r_{\mathrm{contrast}} = C - 1 = r_{\mathrm{task}}$), and parity order $2 \le k_{\mathrm{par}} < d$, so $M_0 := \binom{d}{k_{\mathrm{par}}} \ge d \ge 3$ (the full-set case $k_{\mathrm{par}} = d$ leaves only $M_0 = 1$ subset). Consider an unknown uniform $k_{\mathrm{par}}$-sparse parity target $y_{S^*}(x) := \prod_{i \in S^*} x_i$ on $\{\pm 1\}^d$ with $S^* \sim \mathrm{Unif}\binom{[d]}{k_{\mathrm{par}}}$.

\begin{lemma}[Combinatorial Subset-Enumeration Barrier (Single-Subset Correlation Probe Oracle)]
\label{lem:ch17-subset-enumeration-barrier}
In the sparse-parity setup above ($d \ge 3$, $2 \le k_{\mathrm{par}} < d$, $M_0 = \binom{d}{k_{\mathrm{par}}} \ge 3$), under a single-subset correlation probe oracle:
\begin{enumerate}[label=\textup{(\arabic*)},leftmargin=2.2em,itemsep=2pt]
  \item For every integer $1 \le k \le d$ (in particular $k = r_{\mathrm{out}} \le d$ and $k = k_{\mathrm{par}}$),
  \begin{equation}
    \binom{d}{k} \;=\; \prod_{j=0}^{k-1} \frac{d - j}{k - j} \;\ge\; \Bigl(\frac{d}{k}\Bigr)^{\!k}.
    \label{eq:ch17-binom-lower}
  \end{equation}
  \item Every distinct subset $S \subseteq [d]$ with $|S| \le k_{\mathrm{par}}$ and $S \neq S^*$ satisfies $\mathbb{E}_{x \sim \mathrm{Unif}(\{\pm 1\}^d)}\allowbreak[y_{S^*}(x)\allowbreak\prod_{i \in S} x_i] = 0$.
  \item Across $T$ adaptive single-subset correlation probe oracle queries, directly hitting $S^*$ with probability exceeding $1/2$ requires strictly $T > \frac{1}{2}\binom{d}{k_{\mathrm{par}}} \ge \frac{1}{2}(d/k_{\mathrm{par}})^{k_{\mathrm{par}}}$.
  \item Any adaptive estimator $\hat{S}$ outputting a candidate subset after $T$ oracle queries succeeds with probability exceeding $1/2$ only when $T > \frac{1}{2}\binom{d}{k_{\mathrm{par}}} - 1$, equivalently $T \ge \lfloor \frac{1}{2}\binom{d}{k_{\mathrm{par}}}\rfloor$.
\end{enumerate}
\end{lemma}

After $T$ zero correlation probes ($0 \le T < M_0$), guessing uniformly among the remaining $M_0 - T$ subsets achieves exact success probability $(T + 1)/M_0$. The adaptive-estimator bound in part~\textup{(4)} is therefore sharp: at $d = 3$ and $k_{\mathrm{par}} = 2$ ($M_0 = 3$), $T > \frac{1}{2}$ holds if and only if $T \ge 1$, where $T = 0$ gives $\frac{1}{3} \le \frac{1}{2}$ and $T = 1$ gives $\frac{2}{3} > \frac{1}{2}$.

\paragraph{Autonomous zero-enumeration alignment and exponential locking.}
Now consider a structured Data-Laplacian dataset satisfying Theorem~\ref{thm:ch10-autonomous-m2-cesgd}'s hypotheses~\textup{(i)--(iii)} ($\sigma_{\min}(X_{\mathrm{val}}) > 0$, $2 \le L \le L_{\max}$, $r_{\mathrm{out}} = r_{\mathrm{contrast}} = C - 1 = r_{\mathrm{task}}$, $\lambda_{\mathrm{tr}} > 0$) inside the Balanced Ratchet Scale Regime (Definition~\ref{def:ch15-balanced-ratchet-regime}).

\begin{proposition}[Zero-Enumeration Subspace Alignment and Closure]
\label{prop:ch17-spectral-search-collapse}
Under the structured Data-Laplacian hypotheses above, the first simultaneous discrete-jet CE-SGD gradient average~\eqref{eq:general-nc-three-way-shear} aligns $\Delta A_1(0)$ directly with $U_{\mathrm{task}} = \mathrm{col}(X_{\mathrm{val}}) \subseteq U_{\mathrm{low}}$ without enumerating subsets of $[d]$, with exact zero coherent orthogonal projection and intra-valley residual
\[
  \|\Delta_{\mathrm{res},1}^{\mathrm{intra}}(0)\|_{\mathrm{op}}
  \;\le\;
  \kappa_{\mathrm{emb},1}^2\,\frac{\eta_1^{\mathrm{ep}}}{\lambda_{\mathrm{tr}}}\sqrt{\mathcal{E}_{\mu,W}(d_1)\,\mathcal{E}_{\mu,W}(x)}.
\]
On the arrival event over $\Omega_{\mathrm{rad}}$, which holds with probability at least $1 - \delta_{\mathrm{init}}$ at $(N, d, \varepsilon_{\mathrm{goal}})$-free width $m_*$ with $\theta_0 \in \Omega_{\mathrm{good}}$ and zero mini-batch failure budget, Theorem~\ref{thm:ch10-autonomous-m2-cesgd} drives unregularized, projection-free deterministic epoch-partition CE-SGD from $t = 0$ to $\tau_{\mathrm{ep}}$ with Phase-II hidden drift $\le B_{\mathrm{hid},2}^{\mathrm{II}}$ and readout drift $\le B_{\mathrm{out},2}^{\mathrm{log}}$ (both drift caps independent of $m \ge m_*$ and $\binom{d}{r_{\mathrm{out}}}$).
\end{proposition}

\begin{proposition}[Irreversible Exponential Cross-Entropy Locking]
\label{prop:ch17-ce-locking}
Once any resolved mode attains $C$-way margin $\gamma_s \ge \gamma_0 > 0$, Proposition~\ref{prop:ch13-exponential-vs-quadratic}\textup{(2)} ($\tau = 1$) quenches its cross-entropy residual and curvature exponentially as
\begin{equation}
  |\partial_y\mathcal{L}_{1,y}(f)| \;\le\; (C - 1)e^{-\gamma_0},
  \quad
  \|\nabla\mathcal{L}_{1,y}(f)\|_2^2 \;\le\; 2(C - 1)^2 e^{-2\gamma_0},
  \quad
  \partial_y^2\mathcal{L}_{1,y}(f) \;\le\; (C - 1)e^{-\gamma_0},
  \label{eq:ch17-multiclass-quench}
\end{equation}
while preserving every dormant kernel fiber $\ker J(\theta_t)$ identically (Theorem~\ref{thm:ch10-bregman-margin-loss}\textup{(2)}).
\end{proposition}

For $2$-logit softmax ($C = 2$), bound~\eqref{eq:ch17-multiclass-quench} reduces to $e^{-\gamma_0}$, $2e^{-2\gamma_0}$, and $e^{-\gamma_0}$. Suppressing residuals below any tolerance $\varepsilon_{\mathrm{q}} > 0$ therefore requires only logarithmic saturation margin $\gamma_0 \ge \max(0, \log((C - 1)/\varepsilon_{\mathrm{q}}))$.

The boundary separating Lemma~\ref{lem:ch17-subset-enumeration-barrier} from Proposition~\ref{prop:ch17-spectral-search-collapse} is exact. Lemma~\ref{lem:ch17-subset-enumeration-barrier}'s $\frac{1}{2}\binom{d}{k_{\mathrm{par}}}$ hit bound and $\frac{1}{2}\binom{d}{k_{\mathrm{par}}} - 1$ estimator bound govern the single-subset correlation probe oracle, not algebraic solvers such as Gaussian elimination over $\mathbb{F}_2$. Pure parity circuits of order $k_{\mathrm{par}} \ge 3$ sit strictly at vanishing first- and second-order class contrasts, $X_{\mathrm{val}}(\pi) = 0$ and $\Delta\Sigma_{\mathrm{val}}(\pi) = 0$ (Proposition~\ref{prop:ch17-parity-witness}; at $k_{\mathrm{par}} = 2$, $X_{\mathrm{val}}(\pi) = 0$ already blocks single-subset correlation probes while the off-diagonal entry of $\Delta\Sigma_{\mathrm{val}}(\pi)$ stays nonzero). By contrast, zero-centroid second-moment tasks carrying $\Delta\Sigma_{\mathrm{val}}(\pi) \neq 0$ (such as concentric radial shells or $2^P$ pockets) are lifted autonomously via second-jet contrast birth and Rademacher power folding (Proposition~\ref{prop:ch15-phase-zero-birth}, Theorem~\ref{thm:ch15-multimodal-power-folding}, and Corollary~\ref{cor:ch16-multimodal-folding-enclosure}). Under nonzero centroid contrast $\sigma_{\min}(X_{\mathrm{val}}(\pi)) > 0$, Proposition~\ref{prop:ch17-spectral-search-collapse} discharges zero-enumeration $t = 0$ shear alignment and end-to-end deterministic epoch-partition closure, while Proposition~\ref{prop:ch17-ce-locking} seals resolved modes without reverse-pull.

%% file: chapters/ch16b_dimensional_collapse/s04_return_of_the_curse.tex
\subsection{When the Curse Returns}
\label{sec:ch17-stage4-converse}

No learner defeats the curse of dimensionality on unstructured spectra. Volume lower bounds and no-free-lunch obstructions constrain neural networks just as tightly as classical estimators. The strength of the Data-Laplacian framework is that it predicts \emph{exactly when} dimensional relief vanishes. Whenever the observer-side Data Laplacian loses its low-dimensional gap, its hierarchical shell separation, or its coarse spectral dominance, Stages~1--3 switch off one by one.

\begin{proposition}[Return of the Curse on Flat or Disconnected Spectra]
\label{prop:ch17-curse-return-converse}
Each structural failure below disables its corresponding collapse stage unconditionally:
\begin{enumerate}[label=\textup{(\arabic*)},leftmargin=2.2em,itemsep=2pt]
  \item \emph{Stage~1 full-rank barrier:} At $r_{\mathrm{low}} = d$ (no $U_{\mathrm{low}}^\perp$, e.g.\ $r_{\mathrm{out}} = d$), every isotropic $\delta_\parallel$-ball cover of $B_2^d(R_\parallel) \subset \mathbb{R}^d$ obeys $M_{\mathrm{iso}} \ge (R_\parallel/\delta_\parallel)^d$.
  \item \emph{Stage~1 invisible or disconnected support:} On opposite labels, $L_1(x_{\mathrm{test}}^{(b)} - x_{\mathrm{test}}^{(a)}) = 0$ forces $\min(\gamma_a, \gamma_b) \le 0$ at any depth or bias (Proposition~\ref{prop:ch10-memorization-nontransfer}\textup{(1)}); $K(x_{\mathrm{tr}}, x_{\mathrm{test}}) = 0$ ($\kappa_{\mathrm{cov},c,\pi} = 0$) gives zero test control from Dirichlet smoothness.
  \item \emph{Stage~2 gap-bridging confluences:} On $1 \le r < R$ ($R \ge 2$, Definition~\ref{def:tree-like-data-dag}), the DC-vanishing self-adjoint confluence $\mathcal{E}_{\mathrm{conf}}(u) = \varepsilon\|\mathcal{Q}_r u\|^2$ with $\varepsilon \ge \lambda_{r+1} - \lambda_r$ collapses separation of $\mathrm{ran}(\mathcal{Q}_r)$ and $\mathrm{ran}(\mathcal{Q}_{r+1})$ (Theorem~\ref{thm:10-4-dag}\textup{(3)}).
  \item \emph{Stage~2 cross-branch targets:} Any target with $\|\mathcal{Q}_{r_1} y\|^2 \ge \delta > 0$ on $r_1 > r_0$ obeys $\mathcal{E}_{\mathrm{DAG}}(y) \ge \lambda_{r_1}\delta > \lambda_{r_0}\delta$ (Theorem~\ref{thm:10-5-bundling}\textup{(3)}), breaking $V_y \le V_{r_0}$.
  \item \emph{Stage~3 random-label flattening:} For $\tau \sim \mathrm{Unif}(S_N)$ ($g_\tau(s) := g(\tau(s))$, $\pi_s = 1/N$, $N \ge 2$), Theorem~\ref{thm:ch18-dlap-coherence-law} gives $\mathbb{E}_\tau[D_{\mathrm{Lap}}(g_\tau)] = \frac{\operatorname{tr}(L_W)}{(N - 1)\lambda_{\max}}\frac{\mathrm{Var}_\pi(g)}{E_2}$.
  \item \emph{Coherent collapse and spike memorization:} Theorem~\ref{thm:ch18-dlap-coherence-law} gives
  \[
    E_{\mathrm{coh}}/E_2 \le 1 - D_{\mathrm{Lap}}(g)
    \qquad\text{($E_{\mathrm{coh}} = 0$ at $D_{\mathrm{Lap}}(g) = 1$)}.
  \]
  By Proposition~\ref{prop:ch10-memorization-nontransfer}\textup{(2)--(3)}, $N$-spike $\JMk{k}$ memorizers fit $N$ points to margin $\gamma_{\mathrm{tr}}$ yet yield $\min(\gamma_a, \gamma_b) \le 2 N A_{\max}\varphi_{\mathrm{tail}}(R_{\mathrm{sep}}) \le \varepsilon_{\mathrm{test}}$ at separation $R_{\mathrm{sep}}$.
\end{enumerate}
\end{proposition}

In part~\textup{(5)}, uniform $K_N$ hits $D_{\mathrm{Lap}}(g_\tau) \equiv 1$ for every nonzero centered label; in part~\textup{(6)}, compact tails yield $\min(\gamma_a, \gamma_b) \le 0$. The disconnected-support failure in part~\textup{(2)} matches the disconnected-pocket witness of Section~\ref{sec:dlap-continuous-law}, while part~\textup{(5)} approaches~$1$ on flat high-conductance spectra. To exhibit an explicit deterministic witness where Stage~3 switches off cleanly, equip $\{\pm 1\}^d$ with $\pi = \mathrm{Unif}(\{\pm 1\}^d)$ and the Hamming-distance-$1$ normalized Laplacian $L_{\mathrm{sym}} := I - \frac{1}{d}A_{\mathrm{cube}}$. Its spectral gap is $\lambda_1(L_{\mathrm{sym}}) = 2/d$ and its top eigenvalue is $\lambda_{\max}(L_{\mathrm{sym}}) = 2$.

\begin{proposition}[High-Order Parity Witness on the Boolean Hypercube]
\label{prop:ch17-parity-witness}
On $(\{\pm 1\}^d,\allowbreak \mathrm{Unif}(\{\pm 1\}^d),\allowbreak L_{\mathrm{sym}})$, every parity character $y_{S^*}(x) :=\allowbreak \prod_{i \in S^*} x_i$ ($S^* \subseteq [d]$, $|S^*| = k_{\mathrm{par}} \ge 1$) is $\pi$-centered and an exact eigenfunction of $L_{\mathrm{sym}}$ with eigenvalue $2 k_{\mathrm{par}}/d$ and normalized Dirichlet index
\begin{equation}
  D_{\mathrm{Lap}}(y_{S^*}) \;=\; \frac{k_{\mathrm{par}}}{d}.
  \label{eq:ch17-parity-dlap}
\end{equation}
Consequently:
\begin{enumerate}[label=\textup{(\arabic*)},leftmargin=2.2em,itemsep=2pt]
  \item Every $k_{\mathrm{par}} \ge 1$ saturates or violates the spectral threshold $\lambda_1/\lambda_{\max} = 1/d$, yielding $1 - (\lambda_{\max}/\lambda_1)D_{\mathrm{Lap}}(y_{S^*}) = 1 - k_{\mathrm{par}} \le 0$; full parity $k_{\mathrm{par}} = d$ achieves $D_{\mathrm{Lap}}(y_{[d]}) = 1$ ($E_{\mathrm{coh}} = 0$).
  \item Every parity of order $k_{\mathrm{par}} \ge 2$ annihilates the population class-contrast matrix, $X_{\mathrm{val}}(\pi) = 0$ ($\sigma_{\min}(X_{\mathrm{val}}(\pi)) = 0$), extinguishing Stage~3 step-$0$ linear alignment, whereas the $k_{\mathrm{par}} = 1$ dictator $y = x_1$ retains $\sigma_{\min}(X_{\mathrm{val}}(\pi)) = 1$.
\end{enumerate}
\end{proposition}

Formula~\eqref{eq:ch17-parity-dlap} uses the $\lambda_{\max}(L_{\mathrm{sym}}) = 2$ normalization, which is half the unnormalized Rayleigh quotient $2k_{\mathrm{par}}/d$, and marks the exact boundary with Proposition~\ref{prop:ch17-spectral-search-collapse}. Pseudorandom and cryptographic hash functions behave analogously at the level of the Data Laplacian: their Walsh--Fourier energy spreads across high-order parity modes with negligible low-frequency mass, mirroring the shuffled-label expectation $\mathbb{E}_\tau[D_{\mathrm{Lap}}(g_\tau)] = \frac{\operatorname{tr}(L_W)}{(N-1)\lambda_{\max}}\frac{\mathrm{Var}_\pi(g)}{E_2}$ ($= 1$ on $K_N$) of Theorem~\ref{thm:ch18-dlap-coherence-law}. Neither ambient nuisance collapse, nor hierarchical quotient cutoff, nor step-$0$ spectral alignment can fire.

\begin{remark}[Low-Order Embedded Parity vs.\ High-Order Flat Spectra]
\label{rem:ch17-low-vs-high-parity}
A sharp distinction separates low-order embedded parity from high-order flat-spectrum parity. At general width $m \ge 2$ and ambient dimension $d \ge 2$ atop arbitrary orthogonal background weights $W_\perp$, Theorem~\ref{thm:init-necessity-sufficiency} proves that across any globally non-decreasing $\sigma \in \JMk{k_*}^{\mathrm{qm}}(0)$---without unit masking, manual $b_2$ resets, or same-sign planting---two-phase pure $B = 3$ proper mini-batch discrete-jet CE-SGD from i.i.d.\ Rademacher readout $w_2(0)$ escapes the $W_1(0) = W_\perp$ symmetry saddle macroscopically whenever $D(T_1) \neq 0$, whereas linearized NTK and full-batch ($B = 4$) CE-SGD remain paralyzed at loss $\ge \log 2$. By contrast, at high order $k_{\mathrm{par}} = \Theta(d)$, the entire Dirichlet index $D_{\mathrm{Lap}}(y_{S^*}) = k_{\mathrm{par}}/d = \Theta(1)$ sits in the flat-spectrum memorization regime.
\end{remark}

The three-stage collapse established in this chapter completes the positive answer to \emph{why neural networks generalize}. Generalization arises from low-rank macro-valley geometry, discrete hierarchical Data-DAG quotients, and coarse-to-fine spectral Ratchet ordering. Table~\ref{tab:ch17-three-stage-collapse} unifies all three collapse stages alongside the flat-spectrum converse of this section (with balanced-class $C$-scaling reducing to $\Omega(C\log(C/\delta_{\mathrm{data}}))$ at $\sigma_{\parallel,\pi}^2 = 0$ or on discrete quotient DAGs of Theorem~\ref{thm:ch17-hierarchical-quotient-collapse}, versus $\Omega\bigl(C^2\sigma_{\parallel,\pi}^2/(\delta_{\mathrm{data}} R_{X,\pi}^2)\bigr)$ for continuous valleys with $\sigma_{\parallel,\pi}^2 > 0$ under fixed total energy $\|X_{\mathrm{val}}(\pi)\|_F^2 \le R_{X,\pi}^2$, improving to $\Omega\bigl(C^2\sigma_{\parallel,\pi}^2\log(C/\delta_{\mathrm{data}})/R_{X,\pi}^2\bigr)$ under bounded valley radius). Chapter~\ref{sec:necessity-sufficiency} now examines the converse question for every structural pillar. It pairs joint sufficiency with explicit failure witnesses when the Data Laplacian~\textup{(\textbf{T1})}, localized Jet Mother Wavelets~\textup{(\textbf{M2})}, or non-degenerate initialization is removed.

\begin{table}[ht]
\centering
\footnotesize
\setlength{\tabcolsep}{5pt}
\renewcommand{\arraystretch}{1.30}
\caption{Three-stage dimensional collapse under~\textup{(\textbf{T1})}, classical baselines, and the flat-spectrum converse.}
\label{tab:ch17-three-stage-collapse}
\begin{tabular}{@{}>{\raggedright\arraybackslash}p{0.20\textwidth}>{\raggedright\arraybackslash}p{0.22\textwidth}>{\raggedright\arraybackslash}p{0.24\textwidth}>{\raggedright\arraybackslash}p{0.26\textwidth}@{}}
\toprule
Stage / Regime & Effective Size & Sample or Depth Law & Geometric Mechanism \\
\midrule
\textbf{Stage~1: Ambient}\newline $d \to r_{\mathrm{low}}$ & $M_{\mathrm{val}} = C$ valleys\newline vs.\ $(R/\delta)^d$ cover & $N \ge N_{\min}^{\mathrm{macro}}$ ($d$-free)\newline $2 \le L \le L_{\max}$ & Anisotropic filter damps $U_{\mathrm{low}}^\perp$ without ambient meshing. \\
\addlinespace[4pt]
\textbf{Stage~2: Hierarchy}\newline $r_{\mathrm{low}} \to C$ & $\sum_\ell |S_{\ell-1}| M_\ell$ nodes\newline vs.\ $\prod_{\ell=1}^L M_\ell$ flat & $N \ge \lceil\tfrac{12}{\pi_{\min,\pi}}\log\tfrac{2C}{\delta_{\mathrm{data}}}\rceil$\newline terminal $M_{\mathrm{final}} = C$ & Data-DAG quotients cut below coarse shell $r_0$. \\
\addlinespace[4pt]
\textbf{Stage~3: Search}\newline $\tbinom{d}{r_{\mathrm{out}}} \to \sum$ & Rank-$r_{\mathrm{out}}$ subspace\newline vs.\ $\tbinom{d}{k_{\mathrm{par}}}$ search & Step-$0$ alignment\newline $(C - 1)e^{-\gamma}$ locking & Shear aligns with $\mathrm{col}(X_{\mathrm{val}})$ and keeps $\ker J$ invariant. \\
\addlinespace[4pt]
\textbf{Converse: Flat}\newline $D_{\mathrm{Lap}} = 1$ & No reduction\newline $M_{\mathrm{iso}} \ge (R_\parallel/\delta_\parallel)^d$ & $D_{\mathrm{Lap}} = k_{\mathrm{par}}/d$\newline $E_{\mathrm{coh}} = 0$ at $D_{\mathrm{Lap}} = 1$ & Spike memorization fits data with zero unseen transfer. \\
\bottomrule
\end{tabular}
\end{table}

\paragraph{Bibliographical notes.}
Hierarchical escapes from the curse of dimensionality connect Theorems~\ref{thm:ch17-cylindrical-collapse}--\ref{thm:ch17-terminal-macro-valley-enclosure} to deep compositional approximation~\cite{arXiv:1905.12882}, hierarchical generative and random-hierarchy models~\cite{arXiv:1612.09057,arXiv:2307.02129,arXiv:2505.07067}, and Boolean staircase complexity~\cite{arXiv:2202.08658,arXiv:2302.11055}. Complementary single-step feature-learning alignment beyond the kernel regime is analyzed by Ba et al.~\cite{ba2022high}. They also link directly to terminal Neural-Collapse geometry~\cite{arXiv:2008.08186}, Euclidean covering bounds~\cite{vershynin2018hdp,wainwright2019hds}, and the random-label memorization paradox~\cite{arXiv:1611.03530,arXiv:1906.08034}.

%% file: chapters/ch17_necessity_sufficiency/index.tex
\section{Sufficiency and Failure Witnesses}
\label{sec:necessity-sufficiency}

Chapters~\ref{sec:antilazy-ratchet-metric}--\ref{sec:dimensional-collapse} established the positive theory of finite-step feature learning and generalization. Under a low-frequency valley Laplacian~\textup{(\textbf{T1})}, redundant multistage layers~\textup{(\textbf{M1})}, localized Jet Mother Wavelets~\textup{(\textbf{M2})}, and self-quenching finite-step descent~\textup{(\textbf{T2})}, Ratchet Flow closes simultaneous feature learning (Theorem~\ref{thm:ch10-autonomous-m2-cesgd}) and unseen-test Ratchet Enclosure (Proposition~\ref{prop:ch16-wall2-eintra}, Corollary~\ref{cor:ch16-end-to-end-ratchet}). It also drives three-stage dimensional collapse, whose flat-spectrum converse warns that losing~\textup{(\textbf{T1})} restores the curse of dimensionality (Theorems~\ref{thm:ch17-cylindrical-collapse} and~\ref{thm:ch17-hierarchical-quotient-collapse}, Propositions~\ref{prop:ch17-spectral-search-collapse}--\ref{prop:ch17-curse-return-converse}).

We now examine the converse question: which concrete failures arise when each structural pillar is removed? Holding~\textup{(\textbf{M1})} and~\textup{(\textbf{T2})} fixed---with quadratic-loss failure already proved in Proposition~\ref{prop:ch13-exponential-vs-quadratic}\textup{(3)}---three variable pillars remain from Section~\ref{sec:intro-relativity-to-ratchet}: Data Laplacians~\textup{(\textbf{T1})}, Jet Mother Wavelets~\textup{(\textbf{M2})}, and realistic non-degenerate initialization. This chapter pairs each pillar's sufficiency with explicit, observable structural failure witnesses.

\paragraph{Data Laplacians (Section~\ref{sec:dlap-continuous-law}).}
Without valley-Laplacian coherence across inputs and labels, gradients lose the low-frequency common mode that drives Ratchet elevation. Single-valley coherence $E_{\mathrm{coh}}$ shrinks as the normalized Dirichlet index $D_{\mathrm{Lap}} \in [0, 1]$ approaches~$1$ and vanishes at $D_{\mathrm{Lap}} = 1$ (Theorem~\ref{thm:ch18-dlap-coherence-law}). Under uniform shuffling when $\lambda_1 < \lambda_{\max}$, or identically on $K_N$ and full parity $k_{\mathrm{par}} = d$ (Propositions~\ref{prop:ch17-curse-return-converse}\textup{(5)} and~\ref{prop:ch17-parity-witness}), optimization degenerates into sample-local $0/1$ wavelet-spike memorization with zero unseen test transfer (Proposition~\ref{prop:ch10-memorization-nontransfer}).

\paragraph{Jet Mother Wavelets (Section~\ref{sec:wavelet-necessity-sufficiency}).}
Both halves of Definition~\ref{def:intro-jet-mother} are required simultaneously: an active discrete $k$-jet core ($\kappa_k > 0$) and an explicit finite-cutoff two-sided tail envelope ($\varphi_{\mathrm{tail}}(Z_{\mathrm{cut}})$ separating the operating window from distant outliers). Dropping the active core collapses depth or leaks background DC crosstalk, whereas zero-mean odd-moment jet wavelets cancel constant DC bias while preserving mixed-Hessian sensitivity. Dropping tail localization admits superlinear witnesses such as $\sigma_{\mathrm{mal}}(z) = \max(0, z - Z_0)^2$, where sparse $\pm\Theta(\sqrt{m})$ pre-activation outliers monopolize the dual sensitivity frame even under fixed radial $\ell_2$ energy (Theorem~\ref{thm:ch10-wavelet-rms-spike-immunity}, Proposition~\ref{prop:ch18-superlinear-outlier-monopoly}).

\paragraph{Realistic Initialization (Section~\ref{sec:init-necessity-sufficiency}).}
Ratchet Flow cannot launch from a flat dead zone or an oversized lazy readout head, which condition~\textup{(\textbf{R1})} of Definition~\ref{def:ch15-balanced-ratchet-regime} rules out. Unplanted data-blind Rademacher draws at Balanced Ratchet scale yield a coercive pullback Gram frame ($G_B \succ 0$) and drive all-layer epoch-partition CE-SGD ($K \ge 2$) to macroscopic motion across every stage (Corollary~\ref{cor:ch18-active-window-sufficiency}, via Theorem~\ref{thm:ch10-autonomous-m2-cesgd}).

Conversely, shifting initial pre-activations into a flat left tail freezes all weights permanently (Proposition~\ref{prop:ch18-dead-zone-freeze}), and parity-coordinate symmetry atop arbitrary orthogonal background weights $W_\perp$ paralyzes NTK and full-batch ($B = 4$) CE-SGD at risk $\ge \log 2$ (Proposition~\ref{prop:ch18-parity-saddle-paralysis}). Yet on globally non-decreasing $\sigma \in \JMk{k_*}^{\mathrm{qm}}(0)$, two-phase $B = 3$ mini-batch CE-SGD from i.i.d.\ Rademacher $w_2(0)$ escapes the general-$(m, d)$ parity saddle atop arbitrary background weights $W_\perp$ to any $\varepsilon_{\mathrm{goal}} \in (0, \log 2)$ with macroscopic hidden motion (Theorem~\ref{thm:init-necessity-sufficiency}).

Together with Proposition~\ref{prop:ch13-exponential-vs-quadratic}, Sections~\ref{sec:dlap-continuous-law}--\ref{sec:init-necessity-sufficiency} complete the sufficiency and failure-witness ledger summarized in Table~\ref{tab:three-pillars-necessity}. In Section~\ref{sec:intro-glossary}'s epistemic classification, Theorems~\ref{thm:ch18-dlap-coherence-law} and~\ref{thm:ch10-wavelet-rms-spike-immunity} and Propositions~\ref{prop:ch10-memorization-nontransfer}, \ref{prop:ch18-superlinear-outlier-monopoly}, \ref{prop:ch18-dead-zone-freeze}, and~\ref{prop:ch18-parity-saddle-paralysis} are \textbf{[Unconditional Identity]} laws, whereas Corollary~\ref{cor:ch18-active-window-sufficiency} and Theorem~\ref{thm:init-necessity-sufficiency} are \textbf{[Full Trajectory Discharge]} results.

\input{chapters/ch17_necessity_sufficiency/s01_data_laplacian_necessity_sufficiency}
\input{chapters/ch17_necessity_sufficiency/s02_mother_wavelet_necessity_sufficiency}
\input{chapters/ch17_necessity_sufficiency/s03_initialization_necessity_sufficiency}

%% file: chapters/ch17_necessity_sufficiency/s01_data_laplacian_necessity_sufficiency.tex
\subsection{The Data Laplacian}
\label{sec:dlap-continuous-law}

Although SGD never inspects a graph matrix, two complementary mechanisms from earlier chapters explain how structured data acts through an intrinsic Laplacian~\textup{(\textbf{T1})}. On the spatial input axis, Proposition~\ref{prop:ch15-spatial-snr-converse} proved a layerwise SNR dichotomy. Whenever neighboring same-label samples vary transversely to the coherent frame ($Q^\top(h_s - h_{s'}) = 0$), they bypass the growing rank-$r_{\mathrm{task}}$ shear $U_{\mathrm{coh}} Q^\top$, so within-valley Dirichlet noise contracts relative to $\det G_{\mathrm{coh}}$ under $\eta_{\mathrm{c}} = 0$. Proposition~\ref{prop:ch16-wall2-eintra} lifts this mechanism across general~\textup{(\textbf{M1})+(\textbf{M2})} stacks into the finite-depth Perron-cone filter $\hat{c}_{\mathrm{trans},1}^2(c_{\mathrm{trans}}/\lambda_{\mathrm{coh}})^{2(L-1)}\delta_\perp^2$.

Conversely, if opposite-label pairs collapse onto identical hidden representations ($h_{\pi(s)} = h_s$), empirical class contrast vanishes and coherent Gram positive-definiteness fails. On the target label axis, Theorems~\ref{thm:10-4-dag}--\ref{thm:10-5-bundling} showed that semantic labels aligned with coarse Laplacian shells deposit zero energy into fine shells $r > r_0$, whereas cross-branch or randomized labels excite fine shells. This feeds positive Stage~1 ambient collapse (Theorem~\ref{thm:ch17-cylindrical-collapse}) versus the flat-spectrum breakdown converse (Proposition~\ref{prop:ch17-curse-return-converse}), realized deterministically by the parity witness $D_{\mathrm{Lap}}(y_{S^*}) = k_{\mathrm{par}}/d$ (Proposition~\ref{prop:ch17-parity-witness}).

Real datasets rarely sit only at $0\%$ or $100\%$ label noise, so we quantify partial corruption before step $t = 0$ purely from the affinity graph and target field. Let $\pi$ be a probability weight on $\{1, \dots, N\}$ ($\pi_s \ge 0$, $\sum_{s=1}^N \pi_s = 1$), and let $w_{s,s'} = w_{s',s} \ge 0$ be a symmetric affinity graph with Dirichlet energy $\mathcal{E}_W(g) := \frac{1}{2}\sum_{s,s'=1}^N \pi_s \pi_{s'} w_{s,s'}\|g(s) - g(s')\|_2^2$ (Definition~\ref{def:ch14-valley-test-dirichlet}) and self-adjoint Dirichlet Laplacian $L_W$ on $L^2(\pi)$, defined componentwise by $(L_W g)(s) := \sum_{s'=1}^N \pi_{s'} w_{s,s'}(g(s) - g(s'))$. Then $\langle g, L_W g\rangle_{L^2(\pi)} = \mathcal{E}_W(g)$ and $L_W \mathbf{1} = 0$; letting $0 < \lambda_1 \le \lambda_{\max}$ denote the extreme eigenvalues of $L_W$ on $\mathbf{1}^\perp$ (so $\operatorname{tr}(L_W) = \operatorname{tr}(L_W|_{\mathbf{1}^\perp}) \le (N - 1)\lambda_{\max}$), every field $g : \{1, \dots, N\} \to \mathbb{R}^m$ satisfies $\lambda_1 \operatorname{Var}_\pi(g) \le \mathcal{E}_W(g) \le \lambda_{\max} \operatorname{Var}_\pi(g)$. Write $E_2 := \mathbb{E}_\pi[\|g\|_2^2] > 0$ for the second moment and $E_{\mathrm{coh}} := \|\mathbb{E}_\pi[g]\|_2^2$ for the coherent mean energy. The normalized Dirichlet index $D_{\mathrm{Lap}}(g) := \mathcal{E}_W(g) / (\lambda_{\max} E_2) \in [0, 1]$ measures the fraction of target energy spent on high-frequency disagreements across neighboring points inside the same valley.

\begin{theorem}[The Continuous \texorpdfstring{$D_{\mathrm{Lap}}$}{D\_Lap} Coherence Law]
\label{thm:ch18-dlap-coherence-law}
For any probability weight $\pi$, affinity graph $w_{s,s'} \ge 0$, and vector field $g : \{1, \dots, N\} \to \mathbb{R}^m$ with $E_2 > 0$ and Rayleigh spectrum $0 < \lambda_1 \le \lambda_{\max}$, the normalized Dirichlet index $D_{\mathrm{Lap}}(g) \in [0, 1]$ brackets the coherent signal fraction from both sides:
\begin{equation}
  1 - \frac{\lambda_{\max}}{\lambda_1}\,D_{\mathrm{Lap}}(g)
  \;\le\;
  \frac{E_{\mathrm{coh}}}{E_2}
  \;\le\;
  1 - D_{\mathrm{Lap}}(g).
  \label{eq:ch18-dlap-bracket}
\end{equation}
In particular, $D_{\mathrm{Lap}}(g) < \lambda_1 / \lambda_{\max}$ guarantees strictly positive coherent valley drive $E_{\mathrm{coh}} > 0$, whereas the extremal ceiling $D_{\mathrm{Lap}}(g) = 1$ forces $E_{\mathrm{coh}} = 0$ and $\mathbb{E}_\pi[g] = 0$.
\end{theorem}

Under uniform random label shuffling $\tau \sim \mathrm{Unif}(S_N)$ ($g_\tau(s) := g(\tau(s))$) on uniform-weight finite graphs ($\pi_s = 1/N$, $N \ge 2$) with non-degenerate spectrum $\lambda_1 < \lambda_{\max}$, the ceiling $D_{\mathrm{Lap}}(g_\tau) = 1$ is non-generic and attained only when $g_\tau$ lies centered in the $\lambda_{\max}$-eigenspace. The expected Dirichlet index obeys
\[
  \mathbb{E}_{\tau \sim \mathrm{Unif}(S_N)}\bigl[D_{\mathrm{Lap}}(g_\tau)\bigr]
  \;=\; \frac{\operatorname{tr}(L_W)}{(N - 1)\lambda_{\max}}\,\frac{\operatorname{Var}_\pi(g)}{E_2}
  \;<\; 1.
\]
On a uniform complete graph $K_N$, by contrast, $\lambda_1 = \lambda_{\max}$ gives $\operatorname{tr}(L_W) = (N - 1)\lambda_{\max}$, forcing $D_{\mathrm{Lap}}(g_\tau) \equiv 1$ identically for every permutation of any nonzero centered label.

We next explain why the same overparameterized network can fit $100\%$ shuffled labels to zero training error while losing all test accuracy. Under Definition~\ref{def:ch14-valley-test-dirichlet}, let $\Phi(x) = u(L_1 x + b_1)$ combine an additive first-layer extractor $L_1$ with an arbitrary nonlinear upper stack $u$. Let $(x_{\mathrm{test}}^{(a)}, y_a)$ and $(x_{\mathrm{test}}^{(b)}, y_b)$ ($y_a \neq y_b$) be an unseen opposite-class test pair with margins $\gamma_a := \gamma_{\mathrm{margin}}(\Phi(x_{\mathrm{test}}^{(a)}), y_a)$ and $\gamma_b := \gamma_{\mathrm{margin}}(\Phi(x_{\mathrm{test}}^{(b)}), y_b)$.

For general class count $C \ge 2$, consider $N$-spike localized-$\JMk{k}$ memorizers $f(x)_c = b_c + \sum_{s=1}^N \alpha_{s,c}\,w(d_s(x))$ with $|\alpha_{s,c}| \le A_{\max}$ and $|w(u)| \le \varphi_{\mathrm{tail}}(|u|)$ for $|u| \ge Z_{\mathrm{tail}}$. This class is realized by $w = \Delta_h^{(k)}\sigma$ for any $\sigma \in \JMk{k}$ with active point $z_* \in S_{\mathrm{active}}$ and non-increasing tail envelope $\varphi_{\mathrm{tail}}$ (Definition~\ref{def:intro-jet-mother}). Write $\gamma_a(f) := \gamma_{\mathrm{margin}}(f(x_{\mathrm{test}}^{(a)}), y_a)$ and $\gamma_b(f) := \gamma_{\mathrm{margin}}(f(x_{\mathrm{test}}^{(b)}), y_b)$ for the test margins of $f$.

\begin{proposition}[Transverse Blindness and Wavelet-Spike Memorization Failure]
\label{prop:ch10-memorization-nontransfer}
In the setting above, localized memorization fails to transfer to unseen opposite-class test pairs:
\leavevmode
\begin{enumerate}[label=\textup{(\arabic*)},leftmargin=2.2em,itemsep=2pt]
  \item \emph{Transverse kernel blindness:} If $L_1(x_{\mathrm{test}}^{(b)} - x_{\mathrm{test}}^{(a)}) = 0$, fitting training data to any $\gamma_0 > 0$ forces $\Phi(x_{\mathrm{test}}^{(a)}) = \Phi(x_{\mathrm{test}}^{(b)})$ and $\min(\gamma_a, \gamma_b) \le 0$, misclassifying at least one draw regardless of biases.
  \item \emph{Spatial wavelet-spike non-transfer:} Even if $L_1(x_{\mathrm{test}}^{(b)} - x_{\mathrm{test}}^{(a)}) \neq 0$, any $N$-spike memorizer $f$ with $|d_s(x_{\mathrm{test}}^{(a,b)})| \ge R_{\mathrm{sep}} \ge Z_{\mathrm{tail}}$ obeys
  \[
    \min(\gamma_a(f), \gamma_b(f)) \le 2 N A_{\max}\varphi_{\mathrm{tail}}(R_{\mathrm{sep}}).
  \]
  \item \emph{Finite-cutoff $\JMk{k}$ witness:} Given $(N, \gamma_{\mathrm{tr}}, \varepsilon_{\mathrm{test}})$ ($\gamma_{\mathrm{tr}} \ge 0$, $\varepsilon_{\mathrm{test}} > 0$) and any finite cutoff $R_{\mathrm{sep}} \ge Z_{\mathrm{tail}}$ satisfying
  \[
    N\varphi_{\mathrm{tail}}(R_{\mathrm{sep}}) \le \kappa_k/2
    \qquad\text{and}\qquad
    4N\gamma_{\mathrm{tr}}\varphi_{\mathrm{tail}}(R_{\mathrm{sep}})/\kappa_k \le \varepsilon_{\mathrm{test}}
  \]
  (supplied in closed form for every $\varepsilon_{\mathrm{test}} > 0$ on the concrete witnesses of Proposition~\ref{rem:ch7-forward-diff-witnesses}), spikes $w = \Delta_h^{(k)}\sigma$ at $d_s(x_s) = z_*$ ($|d_s(x_{s'})| \ge R_{\mathrm{sep}}$, $s \neq s'$) fit all $N$ points to margin $\gamma_{\mathrm{tr}}$ yet collapse by~\textup{(2)} to $\min(\gamma_a(f), \gamma_b(f)) \le \varepsilon_{\mathrm{test}}$.
\end{enumerate}
\end{proposition}

In~\textup{(2)}, $\varphi_{\mathrm{tail}}(R_{\mathrm{sep}}) \le 0$ forces misclassification ($\gamma_a(f) \le 0$ or $\gamma_b(f) \le 0$); in~\textup{(3)}, the witness obeys $|\alpha_{s,c}| \le 2\gamma_{\mathrm{tr}}/\kappa_k$ and collapses to $\min(\gamma_a(f), \gamma_b(f)) \le 0$ for compactly supported tails ($\varphi_{\mathrm{tail}}(R_{\mathrm{sep}}) = 0$).

Theorem~\ref{thm:ch18-dlap-coherence-law} and Proposition~\ref{prop:ch10-memorization-nontransfer} dissolve the apparent paradox of memorization and generalization coexisting inside one network \cite{arXiv:1611.03530,arXiv:1906.08034}. No discontinuous phase cliff separates the two behaviors: single-valley coherent drive scales smoothly with $1 - D_{\mathrm{Lap}}$. When $D_{\mathrm{Lap}}(y) \ll 1$ and within-valley input dispersion $\mathcal{E}_{\mu,W}(x)/\lambda_{\mathrm{tr}}$ stays small, low-frequency valley coherence dominates step-$0$ label residuals while input coherence sustains Ratchet elevation ahead of $M_{\mathrm{cross}}$ across general~$(N, C)$ valleys (Theorem~\ref{thm:ch10-autonomous-m2-cesgd}). Under random label shuffling, $\mathbb{E}_\tau[D_{\mathrm{Lap}}(g_\tau)] = \frac{\operatorname{tr}(L_W)}{(N-1)\lambda_{\max}}\frac{\mathrm{Var}_\pi(g)}{E_2}$, reaching $D_{\mathrm{Lap}} = 1$ identically on $K_N$ or full parity $k_{\mathrm{par}} = d$ (Propositions~\ref{prop:ch17-curse-return-converse}\textup{(5)} and~\ref{prop:ch17-parity-witness}). The valley common mode then collapses, and wide networks interpolate only via sample-isolated $\JMk{k}$ spikes that vanish on unseen data.

An analogous failure occurs on the input support side of Chapter~\ref{sec:ratchet-enclosure-chapter}'s test bounds~\eqref{eq:unseen-test-risk}--\eqref{eq:unseen-test-risk-pop} (Proposition~\ref{prop:ch16-wall2-eintra}, Corollary~\ref{cor:ch16-end-to-end-ratchet}). If an unseen pocket is completely disconnected from training valleys ($K(x_{\mathrm{tr}}, x_{\mathrm{test}}) = 0$ and $\kappa_{\mathrm{cov},c,\pi} = 0$), both empirical Dirichlet energies $\mathcal{E}_\mu(\bar{f})$ and $\mathcal{E}_{\mu,\nu}(\bar{f})$ vanish while test error equals~$1$. This provides an information-theoretic failure witness whenever valley conductance~\textup{(\textbf{T1})} vanishes completely. Finally, Definition~\ref{def:ch14-valley-test-dirichlet} lifts these discrete graph Dirichlet energies identically to arbitrary Borel probability measures $\pi$ on $\mathbb{R}^d$, including non-atomic $\mathrm{vol}|_{[0,1]^d}$, as consumed by Theorem~\ref{thm:ch17-cylindrical-collapse}.

%% file: chapters/ch17_necessity_sufficiency/s02_mother_wavelet_necessity_sufficiency.tex
\subsection{Jet Mother Wavelets}
\label{sec:wavelet-necessity-sufficiency}

Generic Lipschitz continuity alone does not sustain deep Ratchet Flow; Definition~\ref{def:intro-jet-mother} therefore requires a \emph{Jet Mother Wavelet} $\sigma \in \JMk{k}$ ($k \ge 2$) combining an active $k$-th finite-difference core ($|\Delta_h^{(k)}\sigma(z)| \ge \kappa_k > 0$) with finite-cutoff envelope localization ($|\Delta_h^{(k)}\sigma(z)| \le \varphi_{\mathrm{tail}}(|z|)$ for $|z| \ge Z_{\mathrm{cut}}$, with explicit non-increasing envelope $\varphi_{\mathrm{tail}}$ and finite cutoff $Z_{\mathrm{cut}} \ge Z_{\mathrm{tail}}$). This class includes $\tanh \in \JMk{2}$, $\mathrm{ReLU} \in \JMk{3}$, and quasi-monotone $\JMk{3}^{\mathrm{qm}}(\varepsilon_{\mathrm{dip}})$ ramps such as $\mathrm{GELU}$, $\mathrm{SiLU}$, and $\mathrm{Mish}$ (eq.~\eqref{eq:canonical-jm-qm}), retaining pigeonhole anchor floor $2 w_{\min} - \varepsilon_{\mathrm{dip}} > 0$ for $0 \le \varepsilon_{\mathrm{dip}} < w_{\min}$.

Consider first dropping the \emph{active high-order jet core}. If $\Delta_h^{(2)}\sigma \equiv 0$ everywhere ($\sigma$ affine), the Part~B singular curvature tensor $D^2\Phi$ vanishes identically, symmetry fibers $\ker D\Phi$ never split, and $L$ composed layers collapse into one matrix product. Even among smooth nonlinearities, a zero-mean odd-moment jet mother wavelet cancels constant DC bias across oblique background features. By contrast, strictly positive first-jet slopes leak flat background density across stages, whereas symmetric bumps with vanishing net step have even second differences $\Delta_h^{(2)}$ that lose antisymmetric sensitivity to mixed-Hessian feature correlations.

Consider next dropping \emph{two-sided tail localization} in depth $L \ge 2$. In a shallow network ($L = 1$), hidden neurons never feed into another random stage operator. Once $L \ge 2$, the stage carrier $A_\ell(0) = \mathcal{L}_\ell(\theta_\ell(0)) + S_\ell^{\mathrm{fix}} \in \mathbb{R}^{m_\ell \times m_{\ell-1}}$ (square $W_\ell(0) \in \mathbb{R}^{m \times m}$ in uniform-width MLPs) acts both forward and backward. This creates the $1$-hop self-echo $A_\ell(0) D_{\ell-1} A_\ell(0)^\top \succeq 0$ and produces a sparse set $S$ of large pre-activations $|u_j| \ge Z_0$ even when total energy $\|u\|_2^2 = O(m)$ is bounded. Rescaling radially to fixed mean-square energy ($\widehat{z} := \gamma\sqrt{m}\,z / \|z\|_2$) does \emph{not} remove this obstacle: one aligned row still produces a $\pm\Theta(\sqrt{m})$ spike with $\mathrm{IPR}_4(\widehat{z}) \ge m/4$ (Supporting Lemma~\ref{prop:ch10-rmsnorm-and-conditioning}\textup{(1)}, Appendix~\ref{app:proofs}).

Under Definitions~\ref{def:ch14-grassmannian-bundle} and~\ref{def:ch14-outlier-secant-div}\textup{(1)}, fix width $m \ge 1$, contrast rank $r \ge 1$, a contrast matrix $C$ obeying $|C_{j,b}| \le 1$, scales $\gamma, \gamma_{\mathrm{sp}}, E_{\mathrm{tot}} > 0$, and any jet-mother activation $\sigma \in \JMk{k}$ ($k \ge 2$, including quasi-monotone $\JMk{k}^{\mathrm{qm}}(\varepsilon_{\mathrm{dip}})$ with $0 \le \varepsilon_{\mathrm{dip}} < w_{\min}$ via~\eqref{eq:canonical-jm-qm}). Write $\widetilde{V}^{(k)}$ for the dual wavelet frame, and on radially rescaled pre-activations $\widehat{z} := \gamma\sqrt{m}\,z / \|z\|_2$ set $c_{\mathrm{sp}} := \gamma\gamma_{\mathrm{sp}}/\sqrt{E_{\mathrm{tot}}}$.

\begin{theorem}[Mother-Wavelet Active Floor and Outlier Silencing]
\label{thm:ch10-wavelet-rms-spike-immunity}
In the setting above, the wavelet dual frame $\widetilde{V}^{(k)}$ preserves active bulk energy while silencing large pre-activation outliers:
\leavevmode
\begin{enumerate}[label=\textup{(\arabic*)},leftmargin=2.2em,itemsep=2pt]
  \item \emph{Active-bulk floor:} On any $U \subseteq \{1, \dots, m\}$ with $|\Delta_h^{(k)}\sigma(u_j)| \ge \kappa_k$, $\widetilde{V}^{(k)\top}\widetilde{V}^{(k)} \succeq \kappa_k^2 V_U^\top V_U$.
  \item \emph{Markov outlier silencing:} For $\|u\|_2^2 \le E_{\ell,2}$ and $Z_0 \ge Z_{\mathrm{tail}} > 0$, the set $S := \{j : |u_j| \ge Z_0\}$ obeys
  \[
    \bigl\|\widetilde{V}^{(k)\top}\Pi_S C\bigr\|_F^2
    \le r\,|S|\,\varphi_{\mathrm{tail}}(Z_0)^2 \|V\|_F^2
    \le \frac{r\,E_{\ell,2}}{Z_0^2}\,\varphi_{\mathrm{tail}}(Z_0)^2 \|V\|_F^2.
  \]
  \item \emph{Radially rescaled spike immunity:} For $0 < \|z\|_2^2 / m \le E_{\mathrm{tot}}$ and $c_{\mathrm{sp}}\sqrt{m} \ge Z_{\mathrm{tail}}$, the set $S := \{j : |z_j| \ge \gamma_{\mathrm{sp}}\sqrt{m}\}$ obeys (even if $\mathrm{IPR}_4(\widehat{z}) \ge m/4$)
  \begin{equation}
    \bigl\|\widetilde{V}^{(k)\top}\Pi_S C\bigr\|_F^2
    \le r\,|S|\,\varphi_{\mathrm{tail}}\bigl(c_{\mathrm{sp}}\sqrt{m}\bigr)^2 \|V\|_F^2.
    \label{eq:wavelet-rms-spike}
  \end{equation}
\end{enumerate}
\end{theorem}

Part~\textup{(2)} uses no $\mathrm{IPR}_4$ premise and respects unit-lower-triangular Borel invariance $\det(L G L^\top) = \det G$; bound~\eqref{eq:wavelet-rms-spike} vanishes identically whenever $\varphi_{\mathrm{tail}}(u) = 0$ for all $u \ge Z_{\mathrm{tail}}$.

Conversely, dropping two-sided tail localization admits an immediate superlinear failure witness outside $\JM$ in which sparse outliers hijack the entire dual pairing.

\begin{proposition}[Superlinear Non-Wavelet Outlier Monopoly]
\label{prop:ch18-superlinear-outlier-monopoly}
Fix $Z_0 > 0$ and define the non-localized superlinear ramp $\sigma_{\mathrm{mal}}(z) := \max(0, z - Z_0)^2 \notin \JM$. For any pre-activation vector $u \in \mathbb{R}^m$, frame $V$, and contrast matrix $C$, the $1$-jet slope dual $\widetilde{V}^{\mathrm{mal}}_{j,a} := s_{\mathrm{mal}}(u_j) V_{j,a}$, with algebraic slope $s_{\mathrm{mal}}(z) := 2\max(0, z - Z_0)$, vanishes identically off the outlier set $S := \{j : |u_j| \ge Z_0\}$ and grows linearly without bound on $S$. Consequently, sparse outliers monopolize $100\%$ of the dual pairing:
\[
  \widetilde{V}^{\mathrm{mal}\top} C \;=\; \widetilde{V}^{\mathrm{mal}\top}\Pi_S C.
\]
\end{proposition}

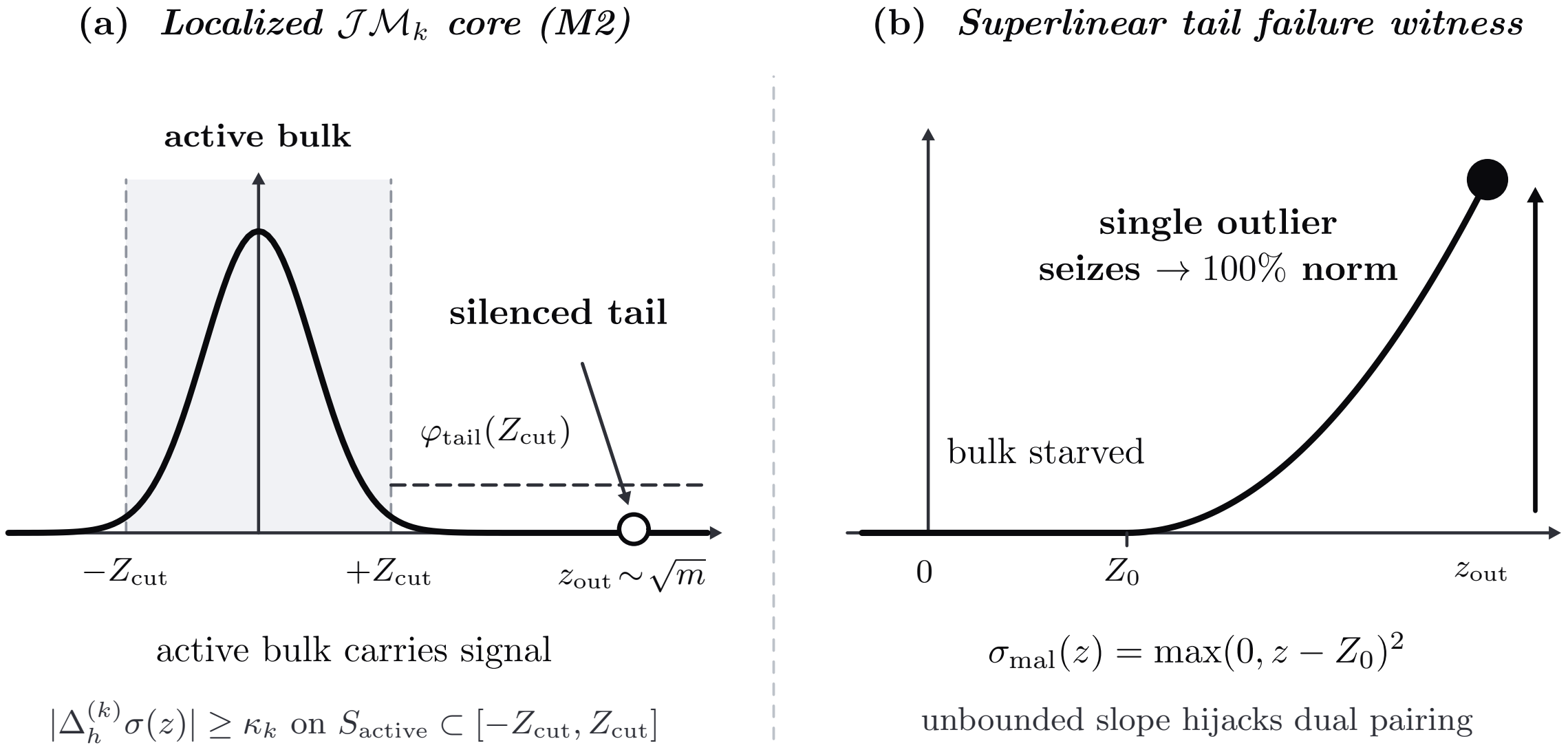
\begin{figure}[ht]
\centering
\resizebox{\textwidth}{!}{\input{figures/fig27_wavelet_silencing_vs_monopoly.tex}}
\caption{Mother-wavelet tail silencing versus superlinear outlier monopoly (Theorem~\ref{thm:ch10-wavelet-rms-spike-immunity} and Proposition~\ref{prop:ch18-superlinear-outlier-monopoly}): \textbf{(a)}~a localized $\JMk{k}$ wavelet core~\textup{(\textbf{M2})} preserves active bulk signal on $S_{\mathrm{active}} \subset [-Z_{\mathrm{cut}}, Z_{\mathrm{cut}}]$ (centered schematic) while silencing a spike $z_{\mathrm{out}} \sim \sqrt{m}$ below $\varphi_{\mathrm{tail}}(Z_{\mathrm{cut}})$; \textbf{(b)}~the non-localized ramp $\sigma_{\mathrm{mal}}(z) = \max(0, z - Z_0)^2$ lets a single outlier seize $100\%$ of the $1$-jet dual pairing while starving the bulk.}
\label{fig:ch18-wavelet-silencing-vs-monopoly}
\end{figure}

Proposition~\ref{prop:ch18-superlinear-outlier-monopoly} gives a concrete $1$-jet structural failure witness isolating the loss of tail localization (while bounded-slope non-$\JM$ profiles with persistent tail differences fail outlier silencing without $100\%$ monopoly). Figure~\ref{fig:ch18-wavelet-silencing-vs-monopoly} juxtaposes tail-localized $\JMk{k}$ outlier silencing against the superlinear monopoly witness.

Both canonical activation families in $\JM$ satisfy Theorem~\ref{thm:ch10-wavelet-rms-spike-immunity} through their deployed wavelet order $k$, without requiring identical first-order tail behavior. For bounded saturating profiles at $k = 2$ ($\tanh \in \JMk{2}$), symmetric $1$-jet secants obey $|\bar{S}_{\mathrm{sym},\tanh,h}(z)| \le \varphi_{\mathrm{tail},1}(|z|) \le \varphi_{\mathrm{tail},1}(Z_1)$ (at finite cutoff $|z| \ge Z_1$) on both tails alongside $\Delta_h^{(2)}\sigma$. For piecewise-linear ramps at $k = 3$ ($\phi_+ \in \JMk{3}$), $\Delta_h^{(3)}\phi_+(z) = 0$ vanishes outside the kink stencil while the constant positive-ray secant $\bar{S}_{\mathrm{sym},\phi_+,h}(z) = 1$ ($z \ge h$) acts as a pure rank-$1$ affine shift. On that positive ray, where $s = \bar{s}\mathbf{1}$ ($\varepsilon_{\mathrm{tail}} = 0$), Borel--Schur orthogonality yields $H_{\mathrm{prev}}^\top\mathrm{diag}(s)Q_2 = H_{\mathrm{prev}}^\top\mathrm{diag}(s - \bar{s})Q_2 = 0$ on fine blocks $Q_2 \perp \mathrm{span}(H_{\mathrm{prev}}, \mathbf{1})$ (Appendix~\ref{app:proofs}).

Smooth quasi-monotone ramps in $\JMk{3}^{\mathrm{qm}}(\varepsilon_{\mathrm{dip}})$ ($\mathrm{GELU}, \mathrm{SiLU}, \mathrm{Mish}$; eq.~\eqref{eq:canonical-jm-qm}) satisfy the identical outlier-silencing bound because adding the linear compensation $\varepsilon_{\mathrm{dip}} z$ in $\sigma_{\mathrm{mon}}(z) := \sigma(z) + \varepsilon_{\mathrm{dip}} z$ is annihilated by $\Delta_h^{(k)}$ for every $k \ge 2$, leaving $\Delta_h^{(k)}\sigma_{\mathrm{mon}} \equiv \Delta_h^{(k)}\sigma$ (Section~\ref{sec:intro-relativity-to-ratchet} and Definition~\ref{def:ch14-outlier-secant-div}\textup{(1)}). They retain the pigeonhole anchor floor $2 w_{\min} - \varepsilon_{\mathrm{dip}} > 0$ and native $z_2 = 0$ anchor $\bar{S}_{\mathrm{sym},\sigma,h}(0) \ge 2 w_{\min}$ in Theorem~\ref{thm:ch10-autonomous-m2-cesgd}.

By contrast, sign-flipping kink profiles or quadratic positive tails ($\max(0, z - Z_0)^2$) break Borel--Schur absorption and let sparse outliers hijack the layer. Jet-mother localization~\textup{(\textbf{M2})} is therefore sufficient to protect general~\textup{(\textbf{M1})+(\textbf{M2})} propagation without $\ell_\infty$ neuron caps---via sample-averaged outlier sets $S_\ell^{\mathrm{neu}}(t)$ in Theorem~\ref{thm:ch10-autonomous-m2-cesgd}, feeding Proposition~\ref{prop:ch16-wall2-eintra} and Theorem~\ref{thm:ch17-cylindrical-collapse} where $(L_\sigma + \varepsilon_{\mathrm{dip}})$ enters~\eqref{eq:ch16-t0-perron-discharge}---while ruling out unbounded superlinear-tail failure witnesses.

%% file: figures/fig27_wavelet_silencing_vs_monopoly.tex
\begingroup
\linespread{1.0}\selectfont\normalfont\normalsize
\setlength{\unitlength}{1pt}%
\setlength{\parindent}{0pt}%
\definecolor{ink}{rgb}{0.04,0.04,0.05}%
\definecolor{slate}{rgb}{0.18,0.19,0.22}%
\definecolor{muted}{rgb}{0.24,0.25,0.28}%
\providecommand{\partsc}[1]{}\renewcommand{\partsc}[1]{{\small\color{slate}P{\scriptsize\kern0.05em A\kern0.05em R\kern0.05em T}~#1}}%
\providecommand{\partch}[1]{}\renewcommand{\partch}[1]{{\scalebox{0.90}{\small\itshape\color{slate} #1}}}%
\providecommand{\partnm}[1]{}\renewcommand{\partnm}[1]{{\small\bfseries\color{ink} #1}}%
\providecommand{\ptitle}[2]{}\renewcommand{\ptitle}[2]{{\small\textbf{(#1)}\ \textit{#2}}}%
\providecommand{\flbl}[1]{}\renewcommand{\flbl}[1]{{\small #1}}%
\providecommand{\fbf}[1]{}\renewcommand{\fbf}[1]{{\small\bfseries #1}}%
\providecommand{\fit}[1]{}\renewcommand{\fit}[1]{{\scalebox{0.90}{\small\itshape\color{slate} #1}}}%
\providecommand{\axlbl}[1]{}\renewcommand{\axlbl}[1]{{\footnotesize\color{slate} #1}}%
\providecommand{\fsm}[1]{}\renewcommand{\fsm}[1]{{\footnotesize #1}}%
\providecommand{\fsmbf}[1]{}\renewcommand{\fsmbf}[1]{{\footnotesize\bfseries #1}}%
\vbox to 224.00bp{\hbox to 456.00bp{\color{ink}%
  \begin{picture}(456.00,224.00)(0,0)%
    \put(0,0){\includegraphics[width=456.00bp,height=224.00bp]{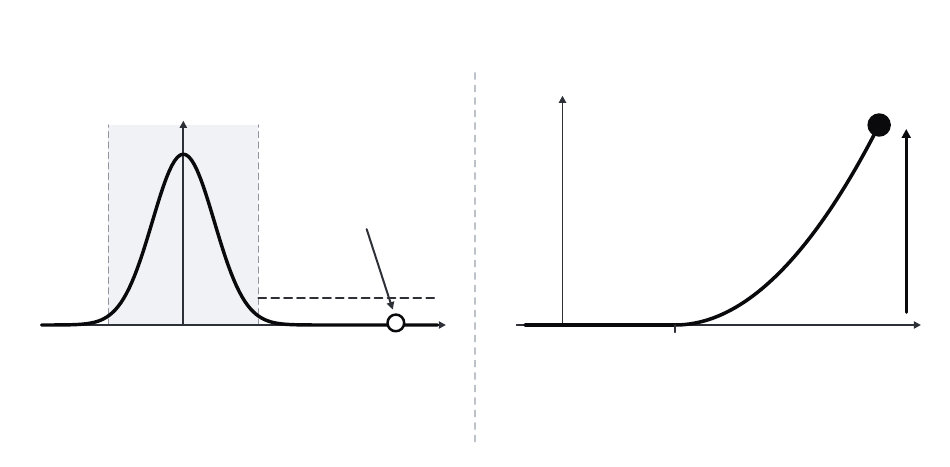}}%
    \put(7.00,204.00){\parbox{214.00bp}{\centering {\small\bfseries (a)\ \ {\itshape Localized $\mathcal{JM}_k$ core \textbf{(M2)}}}}}
    \put(44.00,174.00){\parbox{88.00bp}{\centering {\footnotesize\bfseries active bulk}}}
    \put(32.00,55.00){\parbox{40.00bp}{\centering {\footnotesize $-Z_{\mathrm{cut}}$}}}
    \put(104.00,55.00){\parbox{40.00bp}{\centering {\footnotesize $+Z_{\mathrm{cut}}$}}}
    \put(161.00,54.00){\parbox{58.00bp}{\centering {\footnotesize $z_{\mathrm{out}}\!\sim\!\sqrt{m}$}}}
    \put(119.00,93.00){\parbox{68.00bp}{\centering {\footnotesize $\varphi_{\mathrm{tail}}(Z_{\mathrm{cut}})$}}}
    \put(129.00,126.00){\parbox{82.00bp}{\centering {\small\bfseries silenced tail}}}
    \put(11.00,33.00){\parbox{206.00bp}{\centering {\small active bulk carries signal}}}
    \put(6.00,14.00){\parbox{216.00bp}{\centering {\footnotesize\color{slate}$|\Delta_h^{(k)}\sigma(z)| \ge \kappa_k$ on $S_{\mathrm{active}} \subset [-Z_{\mathrm{cut}}, Z_{\mathrm{cut}}]$}}}
    \put(236.00,204.00){\parbox{216.00bp}{\centering {\small\bfseries (b)\ \ {\itshape Superlinear tail failure witness}}}}
    \put(260.00,55.00){\parbox{20.00bp}{\centering {\footnotesize $0$}}}
    \put(312.00,55.00){\parbox{24.00bp}{\centering {\footnotesize $Z_0$}}}
    \put(404.00,55.00){\parbox{36.00bp}{\centering {\footnotesize $z_{\mathrm{out}}$}}}
    \put(276.00,88.00){\parbox{62.00bp}{\raggedright {\small bulk starved}}}
    \put(293.00,144.00){\parbox{114.00bp}{\centering {\small\bfseries single outlier}\\[-1pt]{\small\bfseries seizes $\to 100\%$ norm}}}
    \put(239.00,33.00){\parbox{210.00bp}{\centering {\small $\sigma_{\mathrm{mal}}(z) = \max(0, z - Z_0)^2$}}}
    \put(237.00,14.00){\parbox{214.00bp}{\centering {\footnotesize\color{slate}unbounded slope hijacks dual pairing}}}%
  \end{picture}\hss}\vss}%
\endgroup

%% file: chapters/ch17_necessity_sufficiency/s03_initialization_necessity_sufficiency.tex
\subsection{Realistic Initialization}
\label{sec:init-necessity-sufficiency}

Even with a clean valley Laplacian~\textup{(\textbf{T1})} and Jet Mother Wavelets~\textup{(\textbf{M2})}, arbitrary initial weights $\theta_0 \in \Theta$ fail to learn. A realistic initialization---data-blind Rademacher weights across redundant parallel fibers~\textup{(\textbf{M1})} at active, non-lazy scale---must clear three distinct failure barriers simultaneously.

\paragraph{Avoiding dead-zone starvation.}
A Jet Mother Wavelet $\sigma \in \JMk{k_*}$ localizes its active contrast core near a transition band while decaying in its tails. Suppose $\sigma$ has a flat left tail $\sigma \equiv 0$ on $(-\infty, -Z_{\mathrm{tail}}^-]$, as for $\phi_+ \in \JMk{3}$ ($Z_{\mathrm{tail}}^- = 0$) or compactly supported $\mathrm{b}_1$. Shifting all initial pre-activations and $\pm h$ stencils into that tail ($Z_{\mathrm{shift}} > R_{\mathrm{init}}$) starves every neuron of secant slope and freezes $(W_1, b_1, W_2)$ permanently. Conversely, drawing redundant units across the active scale-$h$ window places a $(1 - \rho_{\mathrm{out}})m$ bulk on nonzero contrast or symmetric secant slope via the Contrast--Secant Dichotomy. Single-hop $\rho_{\mathrm{out}}$-free width $m \ge C\bigl(r_{\mathrm{task}}^2\log(r_{\mathrm{task}}/\delta) + (r_{\mathrm{task}}/\delta)^{2/3}\bigr)$ yields $G_B \succ 0$ (Theorem~\ref{thm:hinge-fa-bn}), lifting across depth $2 \le L = k + 2 \le L_{\max}$ to the threshold $m_*(k, r_{\mathrm{task}}, \delta_{\mathrm{init}})$ in Theorem~\ref{thm:ch10-autonomous-m2-cesgd}.

\paragraph{Avoiding lazy readout short-circuiting.}
If Stage-$1$ scale or readout step ratios are too large, the linear head $W_{\mathrm{out}}$ fits step-$0$ random features before hidden layers move, quenching margins in a frozen random-feature regime. Condition~\textup{(\textbf{R1})} of the Balanced Ratchet Scale Regime (Definition~\ref{def:ch15-balanced-ratchet-regime}) rules out this short-circuit directly inside Theorem~\ref{thm:ch10-autonomous-m2-cesgd}. Residuals stay alive until every stage ignites macroscopic feature elevation and readout displacement (Corollary~\ref{cor:ch18-active-window-sufficiency}).

\paragraph{Breaking parity-coordinate symmetry.}
Suppose Stage-$1$ weights start at $W_1(0) = W_\perp$ vanishing on active parity coordinates $\{c_1, c_2\}$, with active bias $b_1 = z_2\mathbf{1}_m$. Here $W_\perp$ may be $0$ or carry arbitrary nonzero orthogonal background weights on the remaining $d - 2$ coordinates across all $m$ neurons. On the embedded $\{\pm 1\}^2$ parity slice, initial pre-activations are constant across all four inputs, forcing $f_{\mathrm{NTK}}(x; \theta)$ to be affine in $(x_{c_1}, x_{c_2})$ and paralyzing both $f_{\mathrm{NTK}}$ and full-batch ($B = 4$) CE-SGD at risk $\ge \log 2$ (Proposition~\ref{prop:ch18-parity-saddle-paralysis}). Pure $B = 3$ proper mini-batch CE-SGD from i.i.d.\ Rademacher $w_2(0)$ breaks symmetry immediately and escapes macroscopically (Theorem~\ref{thm:init-necessity-sufficiency}).

Throughout this section, let $\sigma \in \JMk{k_*}$ ($k_* \ge 2$, Definition~\ref{def:intro-jet-mother}) have active witness $z_* \in S_{\mathrm{active}}$, stencil scale $h > 0$, and Lipschitz slope $L_\sigma > 0$, trained from $t = 0$ by discrete-jet Cross-Entropy SGD. By iterated finite differences, there exists $0 \le r_{\mathrm{s}} \le k_* - 2$ giving an active anchor $z_2 := z_* + (r_{\mathrm{s}} + 1)h$ with $|\Delta_h^{(2)}\sigma(z_2 - h)| \ge \kappa_2 := \kappa_{k_*}/2^{k_*-2} > 0$, and we set $s := \operatorname{sign}(\Delta_h^{(2)}\sigma(z_2 - h)) \in \{\pm 1\}$. In Corollary~\ref{cor:ch18-active-window-sufficiency}, quasi-monotone $\sigma \in \JMk{k_*}^{\mathrm{qm}}(\varepsilon_{\mathrm{dip}})$ with $0 \le \varepsilon_{\mathrm{dip}} < w_{\min}$ ($\mathrm{GELU}, \mathrm{SiLU}, \mathrm{Mish}$ at $k_* = 3$, eq.~\eqref{eq:canonical-jm-qm}) are likewise admitted with anchor floor $\bar{S}_{\mathrm{sym},\sigma,h}(z_2) \ge 2 w_{\min} - \varepsilon_{\mathrm{dip}} > 0$. Write $M_{\mathrm{goal}} := \log(\pi_{\min}/(2\varepsilon_{\mathrm{goal}}))$.

\begin{corollary}[Unplanted Active-Window Sufficiency]
\label{cor:ch18-active-window-sufficiency}
Consider any \textup{(\textbf{M1})+(\textbf{M2})} plain stack of depth $2 \le L = k + 2 \le L_{\max}$ ($k \ge 0$, $C \ge 2$) and dataset satisfying the empirical data hypotheses~\textup{(i)--(iii)} of Theorem~\ref{thm:ch10-autonomous-m2-cesgd} ($\sigma_{\min}(X_{\mathrm{val}}) > 0$), with widths $m_\ell \ge m_*(k, r_{\mathrm{task}}, \delta_{\mathrm{init}})$ in the Balanced Ratchet Scale Regime (Definition~\ref{def:ch15-balanced-ratchet-regime}). Then data-blind i.i.d.\ Rademacher initialization $\theta_0 \in \Omega_{\mathrm{good}}$ ($\mathbb{P}[\Omega_{\mathrm{good}}] \ge 1 - \delta_{\mathrm{init}}$)---with zero planted seeds, zero zeroed background rows, and zero fixed hidden relays---drives unregularized, projection-free all-layer simultaneous without-replacement epoch-partition CE-SGD ($[N] = \bigsqcup_{j=1}^K \mathcal{B}_{e,j}$, $K \ge 2$) from $t = 0$ to $\mathcal{L}_{\mathrm{CE}}(\theta_{\tau_{\mathrm{ep}}}) \le \varepsilon_{\mathrm{goal}}$ in $\tau_{\mathrm{ep}} \le E_1 + E_2$ epochs deterministically on $\Omega_{\mathrm{good}}$ (zero $\delta_{\mathrm{mb}}$). Every stage undergoes strictly non-zero certified displacement under Definition~\ref{def:ch15-balanced-ratchet-regime}'s two-timescale norm-ball schedule: $\|A_1(\tau_{\mathrm{ep}}) - A_1(0)\|_F/\sqrt{m_1} > 0$, $\|U_{\mathrm{coh},\ell}(\tau_{\mathrm{ep}})\|_{\mathrm{op}} > 0$ ($2 \le \ell \le L$), and for $M_{\mathrm{goal}} > 0$ every pair $c \neq c'$ obeys
\begin{equation}
  \sqrt{m_L}\bigl\|W_{\mathrm{out}}(\tau_{\mathrm{ep}}) - W_{\mathrm{out}}(0)\bigr\|_F
  \;\ge\;
  \frac{\sqrt{2}\,M_{\mathrm{goal}}}{m_L^{-1/2}\|\bar{h}_c(\tau_{\mathrm{ep}}) - \bar{h}_{c'}(\tau_{\mathrm{ep}})\|_2}
  - \sqrt{m_L}\|W_{\mathrm{out}}(0)\|_F.
  \label{eq:ch18-readout-displacement}
\end{equation}
\end{corollary}

Corollary~\ref{cor:ch18-active-window-sufficiency} follows directly from Theorem~\ref{thm:ch10-autonomous-m2-cesgd}: the readout bias $b_{\mathrm{out}}(\tau_{\mathrm{ep}})$ cancels identically between valleys $c \neq c'$, $M_{\mathrm{goal}} > 0$ forces $\bar{h}_c(\tau_{\mathrm{ep}}) \neq \bar{h}_{c'}(\tau_{\mathrm{ep}})$, and $(e_c - e_{c'})^\top W_{\mathrm{out}}(\tau_{\mathrm{ep}})(\bar{h}_c(\tau_{\mathrm{ep}}) - \bar{h}_{c'}(\tau_{\mathrm{ep}})) \ge 2 M_{\mathrm{goal}}$ yields~\eqref{eq:ch18-readout-displacement} by the triangle inequality. At minimal width $m = 2 < m_*$ on a bipolar axis $\pm\mu_{\mathrm{val}}$, the deterministic antipodal active-cone seed reduction in Appendix~\ref{app:proofs} isolates the same arrival mechanism across bare $L = 1$ and fixed-relay $L = k + 2$.

We next formalize the two initialization failure witnesses, beginning with dead-zone stagnation. Define the initial pre-activation radius $R_{\mathrm{init}} := \max_{i,j}|(W_1(0) x_i)_j + b_{1,j}(0)| + h + Z_{\mathrm{tail}}^-$.

\begin{proposition}[Flat Left-Tail Dead-Zone Freeze]
\label{prop:ch18-dead-zone-freeze}
Suppose $\sigma \equiv 0$ on a flat left tail $(-\infty, -Z_{\mathrm{tail}}^-]$ on a plain stack of depth $L \ge 1$ ($\alpha_{\mathrm{skip},\ell} = 0$). Shifting stage-$1$ initial pre-activations by $Z_{\mathrm{shift}} > R_{\mathrm{init}}$, together with $b_{\ell,j}(0) \le -Z_{\mathrm{tail}}^- - h$ for $\ell \ge 2$, places every pre-activation and $\pm h$ stencil inside $(-\infty, -Z_{\mathrm{tail}}^-]$. This annihilates all forward contrasts and backpropagated secants, locking $(W_\ell(t), b_\ell(t)) = (W_\ell(0), b_\ell(0))$ and $W_{\mathrm{out}}(t) = W_{\mathrm{out}}(0)$ permanently for all $t \ge 0$ ($\theta_t = \theta_0$ absent a trained readout bias). Along any constant plateau $\sigma \equiv c_0$ with zero readout-bias gradient $g_{b_2} = 0$, $g_{W_2} = c_0 g_{b_2} = 0$ likewise freezes all parameters permanently.
\end{proposition}

In Proposition~\ref{prop:ch18-dead-zone-freeze}, $\tilde{h}_1 \equiv 0$ feeds zero into stage~$2$, so $b_{\ell,j}(0) \le -Z_{\mathrm{tail}}^- - h$ keeps every deeper layer inside the dead tail. Both $\phi_+ \in \JMk{3}$ ($Z_{\mathrm{tail}}^- = 0$) and compactly supported $\mathrm{b}_1$ possess exact flat left tails, whereas $\JMk{2}$ $\tanh$ has only exponentially suppressed slopes at large $|z|$.

For the parity-saddle witness, write $f_{\mathrm{NTK}}(x; \theta) := f_{\theta_0}(x) + \langle\nabla_\theta f_{\theta_0}(x),\, \theta - \theta_0\rangle$ for the first-jet (smooth-slice) NTK linearized predictor around $\theta_0$. Fix any width $m \ge 2$, dimension $d \ge 2$ ($c_1 \neq c_2$), and arbitrary background weights $W_\perp \in \mathbb{R}^{m \times d}$ vanishing on $\{c_1, c_2\}$; entries of $W_\perp$ on the remaining $d - 2$ coordinates and all $m$ neurons are unconstrained. Hold the anchor bias fixed at $b_1 = z_2\mathbf{1}_m$ under the baseline-centered gauge~\textup{(\textbf{H-DC1})} ($\sigma(z_2) = 0$; equivalently $\tilde{\sigma} = \sigma - \sigma(z_2)$), and embed $\{\pm 1\}^2$ parity along $(c_1, c_2)$ by setting $x_l = 0$ for $l \notin \{c_1, c_2\}$ and $y(x) = x_{c_1} x_{c_2}$.

\begin{proposition}[NTK and Full-Batch Parity-Saddle Paralysis]
\label{prop:ch18-parity-saddle-paralysis}
On the embedded $\{\pm 1\}^2$ parity slice with $W_1(0) = W_\perp$ and fixed $b_1 = z_2\mathbf{1}_m$, constant seed pre-activations trap both linearized and full-batch dynamics at chance risk:
\leavevmode
\begin{enumerate}[label=\textup{(\arabic*)},leftmargin=2.2em,itemsep=2pt]
  \item \emph{Linearized NTK paralysis:} For any $(w_2(0), b_2(0)) \in \mathbb{R}^m \times \mathbb{R}$, $f_{\mathrm{NTK}}(\cdot; \theta)$ is affine in $(x_{c_1}, x_{c_2})$ for every $(W_1, b_1', w_2, b_2)$, forcing risk $\ge \log 2$.
  \item \emph{Full-batch ($B = 4$) paralysis:} Symmetry forces $q_0 = q_3$ and $q_1 = q_2$, so the $B = 4$ discrete-jet CE-SGD update on $\{c_1, c_2\}$ vanishes identically for all $t \ge 0$, keeping $W_{1,:,\{c_1,c_2\}}(t) \equiv 0$ and risk $\ge \log 2$.
\end{enumerate}
\end{proposition}

On smooth slices, part~\textup{(2)} matches $\nabla_{W_{1,:,\{c_1,c_2\}}}\mathcal{L}_{\mathrm{CE}}(\theta_t) = 0$; whenever $f_{\theta_0} \equiv 0$, the full update vanishes identically (matching $\nabla_\theta\mathcal{L}_{\mathrm{CE}}(\theta_0) = 0$).

To escape the parity saddle of Proposition~\ref{prop:ch18-parity-saddle-paralysis}, assume globally non-decreasing $\sigma \in \JMk{k_*}^{\mathrm{qm}}(0)$ (spanning monotone $\JMk{2}$ and $\JMk{3}$ wavelets). Initialize $W_1(0) = W_\perp$, $b_2(0) = 0$, and i.i.d.\ Rademacher readout $w_2(0) \in \{\pm\delta_0\}^m$ ($\delta_0 > 0$), holding $b_1 = z_2\mathbf{1}_m$ fixed with zero unit masking, zero manual $b_2$ reset, and zero same-sign planting. Define sign groups $G_s := \{j \in [m] : w_{2,j}(0) = s\delta_0\}$ ($m_s := |G_s|$) and $G_{-s} := \{j \in [m] : w_{2,j}(0) = -s\delta_0\}$ ($m_{-s} := |G_{-s}|$); the non-degenerate event $\mathcal{E}_{\mathrm{nd}} := \{m_s \ge 1 \;\wedge\; m_{-s} \ge 1\}$ has probability $1 - 2^{1-m}$. Set $r_{\mathrm{act}} := \kappa_2/(8 L_\sigma) \le h/4$, $w_{\min} := \kappa_2/(4 h)$, and base step $0 < \eta \le \eta_{\max}$, using the explicit calibration constants $V_{\mathrm{slope}}, V_{\mathrm{cap}}, F_{\max}, B_\Psi, \eta_{\max}, q_{\min}, c_{\mathrm{lr}}, \rho_2$ derived in Appendix~\ref{app:proofs}.

We train $(W_1, w_2, b_2)$ by pure $B = 3$ proper mini-batch discrete-jet CE-SGD in two phases with no full-batch switch. In \emph{Phase~1} ($\max_j |W_{1,j,c_1}(t) + W_{1,j,c_2}(t)| < h - r_{\mathrm{act}}/2$), apply the single-corner-omitted batch $\mathcal{B}_1 = \{(1,1), (1,-1), (-1,1)\}$ at uniform rate $\eta$. This preserves exact two-group diagonal symmetry $W_{1,j,l}(t) = W_{\perp,j,l}$ ($l \notin \{c_1, c_2\}$) and $W_{1,j,(c_1,c_2)}(t) = s u_+(t)(1,1)$ on $G_s$ and $-s u_-(t)(1,1)$ on $G_{-s}$, starting from $q_0(0) = 1/2$.

In \emph{Phase~2} ($\max_j |W_{1,j,c_1}(t) + W_{1,j,c_2}(t)| \ge h - r_{\mathrm{act}}/2$), cycle deterministically through the four $B = 3$ subsets $\mathcal{B}^{(r)} = \{\pm 1\}^2 \setminus \{x^{(r)}\}$ ($r \in \{0, 1, 2, 3\}$) at fixed two-timescale stage rates $(c_{\mathrm{lr}}\eta, \eta)$. At Phase~1 exit $T_1$, write $\theta_{\mathrm{out}}(t) := (w_2(t), b_2(t))$, $a_1 := s\sigma(z_2 + 2 s u_+(T_1))$, $\hat{b}_1 := -s\sigma(z_2 - 2 s u_+(T_1))$, $a_2 := s\sigma(z_2 + 2 s u_-(T_1))$, $b_2' := -s\sigma(z_2 - 2 s u_-(T_1))$, and determinant $D(T_1) := a_1 a_2 - \hat{b}_1 b_2'$. For any $\varepsilon_{\mathrm{goal}} \in (0, \log 2)$, set $M^* := 2\log(8/\varepsilon_{\mathrm{goal}})$ and $R_{\mathrm{out}} := \|\theta_{\mathrm{out}}(T_1) - \theta_{\mathrm{out}}^*\|_2$, where $\theta_{\mathrm{out}}^*$ attains uniform margin $M^*$ at $t = T_1$ (Appendix~\ref{app:proofs}).

\begin{theorem}[Pure \texorpdfstring{$B = 3$}{B = 3} Mini-Batch Parity-Saddle Breakout]
\label{thm:init-necessity-sufficiency}
In the two-phase pure $B = 3$ discrete-jet CE-SGD setting above, on the non-degenerate event $\mathcal{E}_{\mathrm{nd}}$ ($\mathbb{P}[\mathcal{E}_{\mathrm{nd}}] = 1 - 2^{1-m}$) the trajectory escapes the parity saddle macroscopically:
\leavevmode
\begin{enumerate}[label=\textup{(\arabic*)},leftmargin=2.2em,itemsep=2pt]
  \item \emph{Phase~1 symmetry breaking:} Step~$1$ yields $u_+(1) = u_-(1) \ge \frac{1}{3}\eta\delta_0 w_{\min} > 0$ and exits in $T_1 \le \lceil 3h/(4\eta q_{\min}\delta_0 w_{\min})\rceil$ steps with
  \[
    \max\bigl(2u_+(T_1), 2u_-(T_1)\bigr) \in [h - r_{\mathrm{act}}/2, h],
    \qquad
    \|W_1(T_1) - W_1(0)\|_F \ge \tfrac{7}{8\sqrt{2}}h > h/2.
  \]
  \item \emph{Phase~2 arrival:} If $D(T_1) \neq 0$, then for any $\varepsilon_{\mathrm{goal}} \in (0, \log 2)$ the trajectory reaches $\mathcal{L}_{\mathrm{CE}}(\theta_\tau) \le \varepsilon_{\mathrm{goal}}$ with $\|W_1(\tau) - W_1(0)\|_F \ge \tfrac{3}{4\sqrt{2}}h > h/2$ in
  \[
    \tau - T_1 \le 4\bigl\lfloor R_{\mathrm{out}}^2/(2\eta\varepsilon_{\mathrm{goal}})\bigr\rfloor
    \le 4\bigl\lceil R_{\mathrm{out}}^2/(\eta\varepsilon_{\mathrm{goal}})\bigr\rceil
    \quad\text{steps.}
  \]
\end{enumerate}
\end{theorem}

Throughout Phase~1, $b_2(t) \in [-F_{\max} - \log 2 - 2\eta/3,\; \eta/3]$, with $2u_\pm(T_1) \in [0, h]$ at exit. In Phase~2, hidden drift obeys $\|\Delta W_{1,j,(c_1,c_2)}\|_1 \le \rho_2$, each four-batch cycle drops $\|\theta_{\mathrm{out}}(t) - \theta_{\mathrm{out}}^*\|_2^2$ by at least $2\eta\varepsilon_{\mathrm{goal}}$, and uniform without-replacement $B = 3$ draws satisfy $\mathbb{E}[\min(\tau - T_1, K)] \le 2 R_{\mathrm{out}}^2/(\eta\varepsilon_{\mathrm{goal}})$ prior to $\ell_1$ drift exit $K$.

\paragraph{Anchor verification of $D(T_1) > 0$.}
Since Phase~1 yields $0 < 2u_\pm(1) \le 2u_\pm(T_1) \le h$, the condition $D(T_1) > 0$ holds unconditionally (even when $u_+(T_1) \neq u_-(T_1)$) in two canonical classes. First, strictly convex ($s = +1$) or concave ($s = -1$) anchors on $[z_2 - h, z_2 + h]$, such as $\tanh$ at $z_2 = \pm h$, yield $a_1 > \hat{b}_1 > 0$ and $a_2 > b_2' > 0$. Second, non-delayed flat-left-tail $\JMk{3}$ activations ($\phi_+$ at $z_2 = 0$) give $\hat{b}_1 = b_2' = 0$ and $a_1, a_2 > 0$. For general $\sigma \in \JMk{k_*}^{\mathrm{qm}}(0)$, $D(T_1) \ge \kappa_2^2/4 > 0$ holds whenever $2u_\pm(T_1) \in [h - r_{\mathrm{act}}/2, h]$ (Appendix~\ref{app:proofs}).

\paragraph{Slope operator at $t = 0$ symmetry breaking.}
The interaction between $B = 3$ breakout and the slope operator at $t = 0$ splits cleanly into two cases. On smooth monotone $\sigma \in \JMk{2}$ ($\tanh$ at $z_2 = 0$, where $\bar{S}_{\mathrm{sym},\tanh,h}(0) = \tanh(h)/h > 0$ agrees in sign with the pointwise slope $1$) or on shifted active $\JMk{3}$ cones ($z_2 > 0$ with stencil inside $(0, \infty)$ on $\phi_+$, Example~\ref{ex:part3-two-by-two-ratchet}), both symmetric-secant descent and pointwise-slope descent break the symmetry saddle. At a kink-centered anchor $z_2 = 0$ on $\phi_+ \in \JMk{3}$, where zero-convention subgradients ($\mathbf{1}_{0 > 0} = 0$) stall at $t = 0$, step-$1$ escape is driven directly by the finite-$h$ $1$-cochain secant $\bar{S}_{\mathrm{sym},\phi_+,h}(0) = \frac{1}{2}$.

Corollary~\ref{cor:ch18-active-window-sufficiency}, Propositions~\ref{prop:ch18-dead-zone-freeze}--\ref{prop:ch18-parity-saddle-paralysis}, and Theorem~\ref{thm:init-necessity-sufficiency} complete the third pillar of our structural triad. Initialization succeeds neither because random features already solve the task nor because arbitrary starting weights flow downhill. Data-blind non-lazy Rademacher draws across redundant~\textup{(\textbf{M1})} units place an active bulk over the $\JMk{k_*}$ transition core while supplying upper layers with a coercive pullback Gram frame $G_B \succ 0$ (Theorem~\ref{thm:hinge-fa-bn}). Even at the $W_1(0) = W_\perp$ parity saddle atop arbitrary background weights on $\sigma \in \JMk{k_*}^{\mathrm{qm}}(0)$, two-phase $B = 3$ mini-batch CE-SGD escapes macroscopically to arbitrary $\varepsilon_{\mathrm{goal}} \in (0, \log 2)$ whenever $D(T_1) \neq 0$, without masking, resets, or planted signs. Table~\ref{tab:three-pillars-necessity} synthesizes sufficiency and failure witnesses for all three pillars across Part~IV.

\begin{table}[ht]
\centering
\footnotesize
\setlength{\tabcolsep}{4pt}
\renewcommand{\arraystretch}{1.30}
\caption{Sufficiency and failure witnesses for the three pillars of Ratchet Closure and Enclosure.}
\label{tab:three-pillars-necessity}
\begin{tabular}{@{}>{\raggedright\arraybackslash}p{0.22\textwidth}>{\raggedright\arraybackslash}p{0.23\textwidth}>{\raggedright\arraybackslash}p{0.23\textwidth}>{\raggedright\arraybackslash}p{0.25\textwidth}@{}}
\toprule
Structural Pillar & Sufficient Mechanism & Failure Witness & Observable Consequence \\
\midrule
\textbf{Data Laplacian}\newline \textup{(\textbf{T1})} & Smooth valleys below spectral gap $\lambda_1/\lambda_{\max}$. & Shuffled labels, parity, or disconnected support. & Coherent drive vanishes ($E_{\mathrm{coh}} = 0$); zero transfer. \\
\addlinespace[4pt]
\textbf{Jet Mother Wavelet}\newline \textup{(\textbf{M2})} & Active $k$-jet core with finite-cutoff tail decay. & Linear maps, even bumps, or superlinear tails. & Mixed curvature collapses; outliers seize full norm. \\
\addlinespace[4pt]
\textbf{Balanced Init.}\newline \textup{(\textbf{M1})} and \textup{(\textbf{R1})} & Active-window draw, non-lazy head; $B = 3$ breakout at parity saddle. & Flat-tail shift, lazy head, or NTK/$B = 4$ symmetry saddle. & Permanent freeze, lazy stall, or chance risk. \\
\bottomrule
\end{tabular}
\end{table}

Each row of Table~\ref{tab:three-pillars-necessity} summarizes a paired theorem cluster with self-quenching descent~\textup{(\textbf{T2})} held fixed (whose quadratic-loss failure is proved in Proposition~\ref{prop:ch13-exponential-vs-quadratic}\textup{(3)}). For~\textup{(\textbf{T1})} (Section~\ref{sec:dlap-continuous-law}), $D_{\mathrm{Lap}}(y) < \lambda_1/\lambda_{\max}$ and $\kappa_{\mathrm{cov},c,\pi} > 0$ (Theorem~\ref{thm:ch18-dlap-coherence-law}) feed noise damping $\hat{c}_{\mathrm{trans},1}^2(c_{\mathrm{trans}}/\lambda_{\mathrm{coh}})^{2(L-1)}$ (Proposition~\ref{prop:ch16-wall2-eintra}), Stage~1 collapse (Theorem~\ref{thm:ch17-cylindrical-collapse}), and test enclosure (Corollary~\ref{cor:ch16-end-to-end-ratchet}), whereas collapsed contrast (Proposition~\ref{prop:ch15-spatial-snr-converse}\textup{(2)}), shuffled labels ($\mathbb{E}_\tau[D_{\mathrm{Lap}}] = \frac{\operatorname{tr}(L_W)}{(N-1)\lambda_{\max}}\frac{\mathrm{Var}_\pi(g)}{E_2}$, equal to $1$ on $K_N$), parity ($k_{\mathrm{par}}/d$, Proposition~\ref{prop:ch17-parity-witness}), spike non-transfer (Proposition~\ref{prop:ch10-memorization-nontransfer}), and flat or disconnected spectra (Proposition~\ref{prop:ch17-curse-return-converse}) break transfer. For~\textup{(\textbf{M2})} (Section~\ref{sec:wavelet-necessity-sufficiency}), active $\kappa_k > 0$ and tail envelope $\varphi_{\mathrm{tail}}(Z_{\mathrm{cut}})$ silence $\pm\Theta(\sqrt{m})$ outliers (Theorem~\ref{thm:ch10-wavelet-rms-spike-immunity}), whereas linear maps ($\Delta_h^{(2)}\sigma \equiv 0$, killing Part~B and depth), nonzero-mean slopes (DC leakage), even bumps (lost mixed-Hessian sign), and superlinear tails $\max(0, z - Z_0)^2$ (Proposition~\ref{prop:ch18-superlinear-outlier-monopoly}) collapse localization. For~\textup{(\textbf{M1})} and~\textup{(\textbf{R1})} (Section~\ref{sec:init-necessity-sufficiency}), unplanted Rademacher draws certify $G_B \succ 0$ and closure (Definition~\ref{def:ch15-balanced-ratchet-regime}, Theorem~\ref{thm:ch10-autonomous-m2-cesgd}, Corollary~\ref{cor:ch18-active-window-sufficiency}) alongside $B = 3$ saddle breakout (Theorem~\ref{thm:init-necessity-sufficiency}), whereas left-tail shifts (Proposition~\ref{prop:ch18-dead-zone-freeze}), lazy readout short-circuits (Theorem~\ref{thm:ch10-autonomous-m2-cesgd}), and NTK or $B = 4$ parity paralysis at risk $\ge \log 2$ (Proposition~\ref{prop:ch18-parity-saddle-paralysis}) halt learning.

\paragraph{Bibliographical notes.}
The contrast between linearized kernel dynamics and finite-width feature learning builds on the Neural Tangent Kernel \cite{arXiv:1806.07572}, lazy-training scale analysis \cite{arXiv:1812.07956}, and mean-field or maximal-update ($\mu$P) scaling \cite{arXiv:1804.06561,arXiv:1805.09545,arXiv:1805.00915,arXiv:2011.14522}. Two-layer representation-learning steps \cite{arXiv:2206.15144,arXiv:2309.15111}, simplex Equiangular Tight Frame geometry in Neural Collapse \cite{arXiv:2008.08186}, and non-asymptotic concentration \cite{vershynin2018hdp,wainwright2019hds} provide complementary tools. Part~IV's deterministic without-replacement epoch-partition holonomy and finite-step mini-batch breakout contrast with convergence analyses of random-reshuffling SGD \cite{haoChenSra2019,mishchenko2020random,rajput2020closing,ahn2020sgd} and continuous mini-batch implicit regularization \cite{smith2021origin}, while connecting to single-step feature learning and staircase complexity \cite{ba2022high,arXiv:2202.08658,arXiv:2302.11055}. On the risk and margin axes, finite-$(m, N, \tau_{\mathrm{ep}})$ Ratchet Enclosure complements asymptotic logistic/cross-entropy implicit margin bias \cite{soudry2018implicit,arXiv:1906.05890} and uniform algorithmic stability \cite{bousquet2002stability}. Variance-preserving random initialization originates with Glorot and Bengio \cite{glorot2010understanding} and He et al.\ \cite{arXiv:1502.01852}, random-label memorization with Zhang et al.\ \cite{arXiv:1611.03530} and Frei et al.\ \cite{arXiv:2101.01152}, and step-$0$ random-feedback alignment with Lillicrap et al.\ \cite{lillicrap2016random}.

%% file: chapters/ch18_limit_purged_calculus/index.tex
\section{Cochain Calculus and Carry--Holonomy Duality}
\label{sec:contagion-infinity}

\emph{Scale-Native Analysis} is the algebraic and polyhedral theory of discrete adaptive systems whose primitive objects are finite transitions, ordered-field flags, and bounded operating polyhedra. Defined directly from ring, order, and polyhedral axioms without reference to limits, completeness, or smooth manifolds, it captures finite-step and kink-native effects not by upper-bounding them away with triangle inequalities, but by isolating their exact algebraic identities (cochain central extensions, Borel--Schur cancellation, and sum-of-squares decompositions) while using order inequalities ($\le$) solely to define the intrinsic positive cones and compact operating polytopes on which they act. The theory stands on three self-contained mathematical vessels (comprising four algebraic structures):
\begin{enumerate}[label=\textup{(\Roman*)},leftmargin=2.4em,itemsep=2pt]
  \item \emph{Transition simplices and Carry cochain algebra} over any commutative ring $R$ (Chapter~\ref{sec:contagion-infinity});
  \item \emph{Log-tropical operating polytopes and finite-cutoff windows} via Farkas interior duality (Chapter~\ref{sec:finite-operating-windows}); and
  \item \emph{Ordered-field split-Borel flags and causal cone compression semigroups} over any linear ordered field $\mathbb{F}$ (Chapter~\ref{sec:part5-scale-native-positioning}).
\end{enumerate}

In the first vessel, the kinematic primitive is not a point equipped with an infinitesimal tangent space, but a finite transition ($1$-simplex) $(x_0 \to x_1)$ and an ordered event schedule $\xi = (\xi_1, \dots, \xi_K)$. Over any commutative ring $R$ and $R$-module $M$, transitions compose in the non-abelian \emph{step-$2$ Carry cochain group}\footnote{The term \emph{Carry} reflects both digital half-adder arithmetic (Chapter~\ref{sec:jet-algebra}) and group cohomology: just as elementary-school addition carry is the $2$-cocycle of a central group extension not captured by single-digit addition (abelianization) \cite{isaksen2002cohomological}, the tensor slot $a \otimes b$ in $(a, A) \star (b, B) = (a + b,\, A + B + a \otimes b)$ is the bilinear $2$-cocycle defining the central extension $0 \to M \otimes_R M \to T^{(2)}(M) \to M \to 0$ (Theorem~\ref{thm:part5-carry-cochain-algebra}\textup{(2)}).} $(a, A) \star (b, B) = (a + b,\, A + B + a \otimes b)$ on $T^{(2)}(M) = M \times (M \otimes_R M)$, retaining the full $2$-cochain cup product without remainder. Over any linear ordered field $\mathbb{F}$, $a \otimes b = \Sym(a \otimes b) \oplus \Skew(a \otimes b)$ splits orthogonally into a symmetric curvature-and-rectification engine ($\Sym$) and a skew-symmetric schedule-holonomy engine ($\Skew$, discrete L\'evy area), while finite-spread operators pair natively as $1$-cochains $\delta\sigma$ against oriented $1$-chains $[z - h, z + h]$.

In the second vessel, positive scale variables lift via $u_i = \log x_i$ to log-tropical space, where non-collinear finite-scale laws---such as linear drift clocks ($\eta T$), quadratic Carry clocks ($\eta^2 T$), and discrete stability ceilings---cut out a \emph{compact interior operating polytope} $P$ certified bounded ($\mathrm{rec}(P) = \{0\}$) by Farkas amplification cycles $G_\gamma > 1$, paired with single-cutoff finite-window ratios on state tails and margins.

In the third vessel, the ground field need only be an arbitrary linear ordered field $(\mathbb{F}, +, \cdot, \le)$ (requiring $\{+, -, \times, \div, \le\}$ alone, such as $\mathbb{Q}$). Hierarchical state spaces carry a coarse-to-fine Borel flag acted upon by the \emph{split solvable Borel group} $B(r, \mathbb{F}) = T(r, \mathbb{F}) \ltimes U(r, \mathbb{F})$ (diagonal scale torus $T(r)$ semidirect inter-stage unipotent shear radical $U(r)$). Gaussian $LDL^\top$ triangularization produces the fundamental Borel relative-invariant ratios---sequential Schur heights $S_k(G) = \Delta_k(G)/\Delta_{k-1}(G)$, annihilating $U(r, \mathbb{F})$ identically without singular full-matrix inversion and yielding radical-free Positivstellensatz sum-of-squares certificates---alongside $\mathrm{GL}_r \times \mathrm{GL}_r$-invariant Pl\"ucker alignment $\rho_{\mathrm{align}}(V, C)$. Spatial composition ($\ell \mapsto \ell + 1$) and temporal updates ($t \mapsto t + 1$) share one morphism class: \emph{causal cone compression semigroups} ($\det r(s) = 1 - s^2 \in (0, 1)$) contracting primal--dual imbalance irreversibly onto aligned null cones.

Stating these three vessels positively from first principles also explains why Book~II introduces dedicated algebraic nouns---\emph{Carry cochains}, \emph{operating polytopes}, \emph{Borel--Schur heights}, and \emph{cone compression semigroups}---rather than writing in the conventional analytic vocabulary of \emph{Taylor remainders}, \emph{non-asymptotic error bounds}, and \emph{perturbed flows}. Conventional analytic categories classify finite-scale terms by their fate under a continuum limit: applying triangle inequalities to sweep $(\delta f)(\delta g)$, finite-cutoff walls, and discrete determinant drops into norm-bounded remainder bins destroys sign, $\Sym \oplus \Skew$ orthogonality, and unipotent Borel shear cancellation along with their exact composition laws ($2$-cocycle central extensions, Farkas polyhedral boundedness, and $\det = 1 - s^2$ semigroup irreversibility). Carving out the minimal algebraic units in which those identities and cone orders close also places two pieces of Book~I's terminology in exact perspective. First, whereas Ehresmann's classical \emph{jet} $J^k(E, F)$ on a smooth manifold \cite{ehresmann1951} denotes an ideal quotient $\mathfrak{m}_x / \mathfrak{m}_x^{k+1}$ that \emph{discards} higher-order terms, $(T^{(2)}(M), \star)$ is a Carry-retaining cochain algebra that discards nothing. Second, whereas Book~I worked over $\mathbb{R}$ while refraining from limit operations, Book~II formulates its algebraic core directly over arbitrary commutative rings $R$ and arbitrary linear ordered fields $(\mathbb{F}, +, \cdot, \le)$ (such as $\mathbb{Q}$). Because a general linear ordered field possesses neither metric completeness, suprema, square roots, nor characteristic roots, independence of the core cochain algebra, Borel--Schur cancellation, and cone compression from continuum calculus and spectral diagonalization follows directly from the axioms of the ground ring and field.

Once the positive algebra is in place, classical continuum calculus and asymptotic scaling limits are recovered at the end as three explicit algebraic degenerations (Table~\ref{tab:book2-paradigm-contrast}): Leibniz derivations $\mathrm{d}(fg) = (\mathrm{d}f)g + f(\mathrm{d}g)$ arise as the \emph{abelianization quotient} $\pi_{\mathrm{ab}}(a, A) = a$ annihilating the central Carry/Holonomy kernel $\{0\} \times (M \otimes_R M)$; asymptotic regimes (gradient flow, NTK, mean-field, Neural-ODE) arise as \emph{facet-deleted boundary rays} sliding into the recession cone $\mathrm{rec}(P) = \ker A \cap \{C v \le 0\}$; and reversible Lie flows ($g_{\mathrm{Cay}}(u) \in SO^+(1, 1, \mathbb{F})$, $\det = 1$) sit at the determinant-$1$ boundary where $(1 - s^2)$ cone compression vanishes. Finite-width neural networks in Book~I (Chapters~\ref{sec:intro}--\ref{sec:necessity-sufficiency}) served as the concrete instance whose rank-drop symmetry strata ($\ker D\Phi_\theta \neq 0$), activation kinks, triangular inter-stage shears, and irreversible margin locking forced all three vessels into view; Section~\ref{sec:contagion-zoo} records Book~I systematically as their worked realization.

\begin{table}[ht]
\centering
\small
\setlength{\tabcolsep}{5.5pt}
\renewcommand{\arraystretch}{1.28}
\caption{The three positive algebraic vessels of \emph{Scale-Native Analysis} (Book~II) and the classical continuum quotients or boundary degenerations recovered from them as corollaries.}
\label{tab:book2-paradigm-contrast}
\begin{tabular}{@{}>{\raggedright\arraybackslash}p{0.19\textwidth}>{\raggedright\arraybackslash}p{0.42\textwidth}>{\raggedright\arraybackslash}p{0.33\textwidth}@{}}
\toprule
Vessel & Positive Scale-Native Structure (Book~II) & Continuum Quotient / Boundary Corollary \\
\midrule
I.\ Carry cochains\newline (Ch.~\ref{sec:contagion-infinity}) & $1$-simplices \& schedules over any commutative ring $R$; $(a,A)\star(b,B)=(a+b,A+B+a\otimes b)$; $\Sym \oplus \Skew$; $1$-chain interval pairing & Abelianization $\pi_{\mathrm{ab}}(a,A)=a$ ($\ker\pi_{\mathrm{ab}} \to 0$) recovering Leibniz derivations $\mathrm{d}(fg)=(\mathrm{d}f)g+f(\mathrm{d}g)$ \\
\addlinespace[3pt]
II.\ Operating polytopes (Ch.~\ref{sec:finite-operating-windows}) & Compact log-tropical interior polytope $P$ ($\mathrm{rec}(P)=\{0\}$ via Farkas cycle $G_\gamma > 1$) and single-cutoff ratios & Facet-deleted recession rays $u_0 + td \in \mathrm{rec}(P)$ ($0/\infty$ limits: gradient flow, NTK, mean-field, ODE) \\
\addlinespace[3pt]
III.\ Borel flags \& cone semigroups (Ch.~\ref{sec:part5-scale-native-positioning}) & Over any ordered field $\mathbb{F}$: split-Borel $B(r,\mathbb{F})=T(r)\ltimes U(r)$ Schur heights $S_k(G)$ ($LDL^\top$ SOS) \& $(1-s^2)$ cone semigroups & Reversible Cayley/Lie boundary ($\det = 1$); $O(r)$ eigendecomposition (needs real-closed/$\mathbb{R}$ roots, broken by $U(r)$) \\
\bottomrule
\end{tabular}
\end{table}

This chapter constructs Vessel~I: \emph{Cochain Calculus and Carry--Holonomy Duality}. Section~\ref{sec:contagion-noncomm} builds the step-$2$ Carry cochain group $(T^{(2)}(M), \star)$, its Alexander--Whitney cup-product pairing, its $\Sym \oplus \Skew$ split and $1$-chain interval evaluation over ordered fields, and its abelianization exact sequence; Section~\ref{sec:contagion-levy} proves schedule-space Discrete Chen--Holonomy Duality; and Section~\ref{sec:contagion-kink} develops piecewise-linear kink Carry alongside ex-post chord versus ex-ante tangent steps. Before giving the general module-theoretic construction, an elementary $2 \times 2$ calculation over $\mathbb{Q}[\eta]$ exhibits Carry composition in action and recovers first-order abelianization as its modulo-$\eta^2$ quotient.

\begin{example}[{Carry Composition of Non-Commuting Endomorphisms over $\mathbb{Q}[\eta]$ and Its Modulo-$\eta^2$ Abelianization}]
\label{ex:part5-holonomy-limit-erasure}
In $M_2(\mathbb{Q})$, let $A_1 := S + K$ and $A_2 := S - K$ decompose into a diagonal symmetric endomorphism $S$ and a skew-symmetric endomorphism $K$:
\[
  A_1 = S + K = \begin{pmatrix} 2 & 1 \\ -1 & 1 \end{pmatrix}, \quad
  A_2 = S - K = \begin{pmatrix} 2 & -1 \\ 1 & 1 \end{pmatrix}, \quad
  S = \begin{pmatrix} 2 & 0 \\ 0 & 1 \end{pmatrix}, \quad
  K = \begin{pmatrix} 0 & 1 \\ -1 & 0 \end{pmatrix}.
\]
Over the polynomial ring $\mathbb{Q}[\eta]$, compose the two discrete affine-step operators in opposite schedule orders, $T_{21}(\eta) := (I_2 - \eta A_2)(I_2 - \eta A_1) = I_2 - 2\eta S + \eta^2 A_2 A_1$ and $T_{12}(\eta) := (I_2 - \eta A_1)(I_2 - \eta A_2) = I_2 - 2\eta S + \eta^2 A_1 A_2$. Subtracting the two schedules isolates the exact quadratic commutator Carry:
\begin{align*}
  T_{21}(\eta) - T_{12}(\eta)
  &\;=\; \eta^2(A_2 A_1 - A_1 A_2) \;=\; 2\eta^2(SK - KS) \\
  &\;=\; 2\eta^2\left[\begin{pmatrix} 0 & 2 \\ -1 & 0 \end{pmatrix} - \begin{pmatrix} 0 & 1 \\ -2 & 0 \end{pmatrix}\right]
   \;=\; 2\eta^2\begin{pmatrix} 0 & 1 \\ 1 & 0 \end{pmatrix}.
\end{align*}
Although $S$ is symmetric and $K$ is skew-symmetric, their Lie bracket $[S, K] = SK - KS$ is a pure off-diagonal \emph{symmetric} shear---the $K = 2$ linear instance of Discrete Chen--Holonomy Duality (Theorem~\ref{thm:part5-chen-holonomy-duality}) pairing the skew schedule area $A_{\mathrm{Levy}}(\xi)$ with $[A_2, A_1]$. At the rational scale $\eta = \frac{1}{2} \in \mathbb{Q}$,
\[
  T_{21}\bigl(\tfrac{1}{2}\bigr) = \begin{pmatrix} 1/4 & 1/4 \\ 1/4 & 1/2 \end{pmatrix}, \quad
  T_{12}\bigl(\tfrac{1}{2}\bigr) = \begin{pmatrix} 1/4 & -1/4 \\ -1/4 & 1/2 \end{pmatrix}, \quad
  T_{21}\bigl(\tfrac{1}{2}\bigr) - T_{12}\bigl(\tfrac{1}{2}\bigr) = \begin{pmatrix} 0 & 1/2 \\ 1/2 & 0 \end{pmatrix},
\]
so starting from $e_1 = (1, 0)^\top$ in the coordinate subspace $W := \mathbb{Q}e_1$, the two schedules land at $T_{21}(\frac{1}{2})e_1 = (\frac{1}{4}, \frac{1}{4})^\top$ and $T_{12}(\frac{1}{2})e_1 = (\frac{1}{4}, -\frac{1}{4})^\top$, exiting $W$ along $e_2 = (0, 1)^\top$ with rational separation $\frac{1}{2}$. Passing afterward to the abelianized first-order quotient $\mathbb{Q}[\eta] \to \mathbb{Q}[\eta]/(\eta^2)$ collapses both schedules to the diagonal operator $T_{21}(\eta) \equiv T_{12}(\eta) \equiv I_2 - 2\eta S \pmod{\eta^2}$, annihilating $[S, K]$ and trapping every iterate inside $W$ (just as the averaged continuous flow $\dot{x} = -S x$ over $\mathbb{R}$ remains confined to $\mathbb{R}e_1$). In Book~I (Chapter~\ref{sec:hyperbolic-coupled-chapter}), $A_1$ and $A_2$ appear as consecutive sub-step operators whose skew-holonomy Carry exits symmetric invariant subspaces deterministically.
\end{example}

\input{chapters/ch18_limit_purged_calculus/s01_log_linear_scaling_calculus}
\input{chapters/ch18_limit_purged_calculus/s03_discrete_l_evy_area}
\input{chapters/ch18_limit_purged_calculus/s04_kink_crossing_carry}

%% file: chapters/ch18_limit_purged_calculus/s01_log_linear_scaling_calculus.tex
\subsection{Step-2 Carry Cochain Algebra and Abelianization Kernel}
\label{sec:contagion-noncomm}

In twentieth-century algebraic geometry, Grothendieck resolved singular intersection and deformation phenomena not by forbidding classical varieties, but by enlarging the coordinate ring to schemes so nilpotent elements ($\varepsilon^2 \neq 0$, $\varepsilon^3 = 0$) survive as first-class algebraic data rather than vanishing on reduced point sets. Simplicial and Hochschild cochain algebra performs the exact finite-scale counterpart for difference operators. Over any commutative ring $R$ and finite transition $(x_0, x_1)$, the $0$-cochain coboundary $(\delta f)(x_0, x_1) := f(x_1) - f(x_0)$ obeys the shifted Leibniz identity
\begin{align*}
  \delta(fg)(x_0, x_1)
  &\;=\; (\delta f)(x_0, x_1)\,g(x_0) + f(x_1)\,(\delta g)(x_0, x_1) \\
  &\;=\; (\delta f)(x_0, x_1)\,g(x_0) + f(x_0)\,(\delta g)(x_0, x_1) + (\delta f)(x_0, x_1)\,(\delta g)(x_0, x_1).
\end{align*}
Pulling the shifted coefficient $f(x_1)$ back to the basepoint $x_0$ exposes an exact non-derivation bimodule defect $(\delta f)(\delta g)$---the $1$-cochain cup product. Retaining that cup product inside the state space rather than dividing by $h$ and passing to $h \to 0$ turns finite increments into a non-abelian cochain group whose abelianization recovers ordinary additive calculus.

Let $R$ be any commutative ring and $M$ any $R$-module. On $T^{(2)}(M) := M \times (M \otimes_R M)$ (identifying $M \otimes_R M \cong R^{d \times d}$ via $a \otimes b \leftrightarrow a b^\top$ when $M = R^d$), define the \emph{cup-product multiplication}
\begin{equation}
  \label{eq:part5-cochain-cup-product}
  (a, A) \star (b, B) \;:=\; \bigl(a + b,\; A + B + a \otimes b\bigr),
\end{equation}
and the \emph{abelianization projection} $\pi_{\mathrm{ab}}(a, A) := a$ (written $\pi_{\mathrm{GF}}$ when $M = \mathbb{R}^P$). On a discrete path complex $\{0, 1, \dots, K\}$ with additive $1$-cochain $g(p, q) := \sum_{i=p+1}^q g_i \in M$ ($0 \le p \le q \le K$), the Alexander--Whitney diagonal $(p, q, r) \mapsto (p, q) \otimes (q, r)$ defines the $2$-cochain cup product $(g \smile g)(p, q, r) := g(p, q) \otimes g(q, r) \in M \otimes_R M$ over $2$-simplices. Let $\sigma_K := \sum_{j=2}^K (0, j-1, j)$ be the basepoint fan triangulation bounding the polygonal loop $\partial\sigma_K = \sum_{j=1}^K (j-1, j) - (0, K)$. Over any linear ordered field $\mathbb{F}$ (where $1 + 1 > 0$ is invertible), write $\Sym(T) := \frac{1}{2}(T + \tau(T))$ and $\Skew(T) := \frac{1}{2}(T - \tau(T))$ for the flip involution $\tau(a \otimes b) := b \otimes a$, and let $\mathbf{j}_2(a) := (a, \frac{1}{2}a \otimes a)$.

\begin{theorem}[Step-2 Carry Cochain Group, Cup-Product Split, and Abelianization Kernel]
\label{thm:part5-carry-cochain-algebra}
For every commutative ring $R$ and $R$-module $M$:
\leavevmode
\begin{enumerate}[label=\textup{(\arabic*)},leftmargin=2em,itemsep=2pt]
  \item \emph{Non-abelian group law and Alexander--Whitney pairing:} $(T^{(2)}(M), \star)$ is a group with two-sided identity $(0, 0)$ and inverse $(a, A)^{-1} = (-a,\, -A + a \otimes a)$. For any sequence $g_1, \dots, g_K \in M$ ($K \ge 1$), the iterated $\star$-product matches the Alexander--Whitney $2$-cochain pairing over the fan triangulation $\sigma_K$:
  \[
    (g_1, 0) \star \cdots \star (g_K, 0)
    \;=\; \Bigl(\sum_{j=1}^K g_j,\; \sum_{j=2}^K (g \smile g)(0, j-1, j)\Bigr)
    \;=\; \Bigl(\sum_{j=1}^K g_j,\; \sum_{1 \le i < j \le K} g_i \otimes g_j\Bigr).
  \]
  \item \emph{Abelianization kernel and central extension:} The map $\pi_{\mathrm{ab}} : T^{(2)}(M) \to M$ is a surjective group homomorphism onto $(M, +)$ fitting into the central short exact sequence
  \[
    0 \longrightarrow M \otimes_R M \xrightarrow{\;\iota\;} T^{(2)}(M) \xrightarrow{\;\pi_{\mathrm{ab}}\;} M \longrightarrow 0
  \]
  ($\iota(C) := (0, C)$), with exact group commutator $[(a, A), (b, B)]_\star = (0,\, a \otimes b - b \otimes a)$. When $M = R^d$ with $R \neq 0$, $\pi_{\mathrm{ab}}$ admits no left inverse $\Phi : M \to T^{(2)}(M)$ for $d \ge 1$, and no group-homomorphism section $s : M \to T^{(2)}(M)$ for $d \ge 2$.
  \item \emph{Orthogonal $\Sym \oplus \Skew$ split over ordered fields:} Over any linear ordered field $\mathbb{F}$ and $M = \mathbb{F}^d$, $M \otimes_{\mathbb{F}} M \cong \mathbb{F}^{d \times d} = \Sym(\mathbb{F}^{d \times d}) \oplus \Skew(\mathbb{F}^{d \times d})$ splits orthogonally under the rational Frobenius pairing $\langle X, Y\rangle_F = \tr(X^\top Y)$. Under componentwise product-module addition $+$, the symmetric slot satisfies parallel dipole rectification $\mathbf{j}_2(+\delta) + \mathbf{j}_2(-\delta) = (0, \delta \otimes \delta)$, while the commutator subgroup equals $[T^{(2)}(\mathbb{F}^d), T^{(2)}(\mathbb{F}^d)]_\star = \{0\} \times \Skew(\mathbb{F}^{d \times d}) \subsetneq \ker\pi_{\mathrm{ab}}$ for every $d \ge 1$.
\end{enumerate}
\end{theorem}

Theorem~\ref{thm:part5-carry-cochain-algebra} establishes the Carry cochain algebra purely from ring axioms, without real completeness, topology, or limits. The same simplicial viewpoint clarifies the role of finite-scale activation secants: for any map $\sigma : \mathbb{F} \to \mathbb{F}$ and finite scale $h > 0$, the symmetric interval evaluation
\[
  \bar{S}_{\mathrm{sym},\sigma,h}(z)
  \;:=\; \frac{\sigma(z + h) - \sigma(z - h)}{2h}
  \;=\; \frac{\langle \delta\sigma,\; [z - h, z + h]\rangle}{2h}
\]
pairs the exact $1$-cochain $\delta\sigma$ directly with the oriented $1$-chain $[z - h, z + h]$ rather than a measure-zero $0$-chain $\{z\}$. For finite-spread transitions, $\bar{S}_{\mathrm{sym},\sigma,h}$ is therefore the native cochain derivative, well-defined directly across nonsmooth kinks.

\begin{example}[Symmetric Carry over Ordered Fields: Antisymmetric Dipoles and $1$-Cochain Hinge Pairing]
\label{ex:part5-sym-dipole-cochain}
Where Example~\ref{ex:part5-holonomy-limit-erasure} isolated the $\Skew$ commutator slot of $\ker\pi_{\mathrm{ab}}$, two complementary phenomena inhabit the orthogonal $\Sym$ slot over any linear ordered field $(\mathbb{F}, +, \cdot, \le)$:
\begin{enumerate}[label=\textup{(\alph*)},leftmargin=2em,itemsep=2pt]
  \item \emph{Antisymmetric dipole rectification in $\ker\pi_{\mathrm{ab}}$:} For any displacement $\delta \in \mathbb{F}^d \setminus \{0\}$, the opposite step-$2$ jets $\mathbf{j}_2(\pm\delta) = (\pm\delta, \frac{1}{2}\delta \otimes \delta) \in T^{(2)}(\mathbb{F}^d)$ sum additively in the fiber module (distinct from sequential group composition $\star$) as $\mathbf{j}_2(+\delta) + \mathbf{j}_2(-\delta) = (0,\, \delta \otimes \delta) \in \{0\} \times \Sym(\mathbb{F}^{d \times d}) \subseteq \ker\pi_{\mathrm{ab}}$: their first-order image $\pi_{\mathrm{ab}} = 0$ cancels identically, while the Carry slot deposits a nonzero rank-$1$ positive-semidefinite tensor $\delta\delta^\top \succeq 0$.
  \item \emph{Zero-remainder $1$-cochain pairing across the positive-part hinge:} On $\mathbb{F}$, let $\phi_+(x) := \max(x, 0)$ denote the piecewise-linear positive-part map and fix a scale $h \in \mathbb{F}_{>0}$. For every $u \in \mathbb{F}$ in the kink-straddling interval $|u| \le h$, one has $u + h \ge 0$ and $u - h \le 0$, so $\phi_+(u + h) = u + h$ and $\phi_+(u - h) = 0$. Pairing the $1$-cochain $\delta\phi_+$ with the $1$-chain $[u - h, u + h]$ therefore yields the exact affine polynomial
  \[
    \bar{S}_{\mathrm{sym},\phi_+,h}(u)
    \;=\; \frac{\langle \delta\phi_+,\; [u - h, u + h]\rangle}{2h}
    \;=\; \frac{1}{2} + \frac{1}{2h}\,u
    \qquad (|u| \le h),
  \]
  with constant positive slope $c_2 = \frac{1}{2h} = \frac{\Delta_h^{(2)}\phi_+(-h)}{2h^2} > 0$ and zero remainder, whereas zero-convention $0$-chain pointwise evaluation at $u = 0$ sees only $\mathbf{1}_{\{0 > 0\}} = 0$ and vanishing off-kink second derivatives. In Book~I, \textup{(a)}~models antisymmetric neuron splits birthing localized wavelets on redundant fibers (Chapters~\ref{sec:jet-algebra} and~\ref{sec:ch2}), while \textup{(b)}~rectifies zero-mean hypercube covariance $\Delta\Sigma_U = r_0^2 I_P \succ 0$ directly into the $(1 \pm \gamma)^t$ power iteration of Main Theorem~II (Theorem~\ref{thm:ch15-multimodal-power-folding},~\eqref{eq:ch15-relu-secant-identity}).
\end{enumerate}
\end{example}

Specializing Theorem~\ref{thm:part5-carry-cochain-algebra} to $M = \mathbb{R}^P$ connects abelianization directly to finite-step trajectories on a \emph{singular stratum} $\Sigma := \{\theta \in \mathbb{R}^P : F_1(\theta) = 0\}$---encompassing rank-drop symmetry fibers ($\ker D\Phi_\theta \neq 0$), activation kinks ($z = 0$), and zero-centroid tasks ($X_{\mathrm{val}} = 0$). For a quadratic finite-step family $\mathcal{U}_\eta(\theta) := \theta + \eta F_1(\theta) + \eta^2 F_2(\theta)$ ($\eta > 0$), denote by $\mathcal{P}_{\mathrm{lim}}$ the algebraic $\bmod\,\eta^2$ ring truncation $\mathbb{R}[\eta]/(\eta^3) \to \mathbb{R}[\eta]/(\eta^2)$ sending $(F_1, F_2) \mapsto (F_1, 0)$ (so $\mathcal{P}_{\mathrm{lim}}(\mathcal{U})_\eta(\theta) := \theta + \eta F_1(\theta)$), and by $\mathcal{R}_S(\mathcal{V})(\theta_0)_\eta := \mathbf{1}_{\{\mathcal{V}_\eta(\theta_0) \notin S\}} \in \{0, 1\}$ the discrete exit indicator from $S \subseteq \mathbb{R}^P$.

\begin{proposition}[Abelianization Projection and Singular-Stratum Non-Commutativity]
\label{thm:part5-forgetful-projection-noncomm}
For $\pi_{\mathrm{GF}} = \pi_{\mathrm{ab}}$ on $T^{(2)}(\mathbb{R}^P)$ (with $\tilde{\pi}_{\mathrm{GF}}(S, C) := (S, 0)$, singular-birth map $\mathcal{R}_{\mathrm{birth}}(S, C)_i := S_i + \sum_{j=1}^P C_{ij}$ leaving $C$ fixed, and $\Sigma_{\mathrm{alg}} := \{(S, C) : S = 0\}$), together with $\mathcal{P}_{\mathrm{lim}}$ and $\mathcal{R}_S$:
\leavevmode
\begin{enumerate}[label=\textup{(\arabic*)},leftmargin=2em,itemsep=2pt]
  \item \emph{Forgetful homomorphism and central kernel:} $\pi_{\mathrm{GF}} : T^{(2)}(\mathbb{R}^P) \to (\mathbb{R}^P, +)$ is a surjective homomorphism with Frobenius-orthogonal central kernel $\ker\pi_{\mathrm{GF}} = \{0\} \times \bigl(\Sym(\mathbb{R}^{P \times P}) \oplus \Skew(\mathbb{R}^{P \times P})\bigr)$, strictly containing $[T^{(2)}(\mathbb{R}^P), T^{(2)}(\mathbb{R}^P)]_\star = \{0\} \times \Skew(\mathbb{R}^{P \times P})$ and admitting no left inverse for $P \ge 1$.
  \item \emph{Singular-stratum non-commutativity:} On $T^{(2)}(\mathbb{R}^P)$ with $P \ge 1$, $\mathcal{R}_{\mathrm{birth}} \circ \tilde{\pi}_{\mathrm{GF}} \neq \tilde{\pi}_{\mathrm{GF}} \circ \mathcal{R}_{\mathrm{birth}}$ (witnessed at $(0, \mathbf{1}\mathbf{1}^\top)$, and for $P \ge 2$ at $[(e_1, 0), (e_2, 0)]_\star$). For quadratic step families $\mathcal{U}_\eta(\theta) = \theta + \eta F_1(\theta) + \eta^2 F_2(\theta)$:
  \begin{itemize}[leftmargin=1.5em,itemsep=1pt,topsep=2pt]
    \item \emph{Regular-point agreement:} For any linear subspace $W \subseteq \mathbb{R}^P$ and $\theta_0 \in W$ with $F_1(\theta_0) \notin W$, there exists $\eta_0 > 0$ such that for all $\eta \in (0, \eta_0)$ (and all $\eta > 0$ if $F_2(\theta_0) \in W$),
    \[
      \mathcal{R}_W(\mathcal{U})(\theta_0)_\eta \;=\; 1 \;=\; \mathcal{R}_W\bigl(\mathcal{P}_{\mathrm{lim}}(\mathcal{U})\bigr)(\theta_0)_\eta.
    \]
    \item \emph{Singular discrepancy:} For any subset $\Sigma \subseteq \mathbb{R}^P$, any $\theta_0 \in \Sigma$ with $F_1(\theta_0) = 0$, and every finite $\eta > 0$ satisfying $\theta_0 + \eta^2 F_2(\theta_0) \notin \Sigma$,
    \[
      \mathcal{R}_\Sigma\bigl(\mathcal{P}_{\mathrm{lim}}(\mathcal{U})\bigr)(\theta_0)_\eta \;=\; 0
      \;\neq\; 1
      \;=\; \mathcal{R}_\Sigma(\mathcal{U})(\theta_0)_\eta,
    \]
    and $\eta^{-2}\bigl(\mathcal{U}_\eta(\theta_0) - \theta_0\bigr) = F_2(\theta_0) \neq 0 = \eta^{-2}\bigl(\mathcal{P}_{\mathrm{lim}}(\mathcal{U})_\eta(\theta_0) - \theta_0\bigr)$.
  \end{itemize}
\end{enumerate}
\end{proposition}

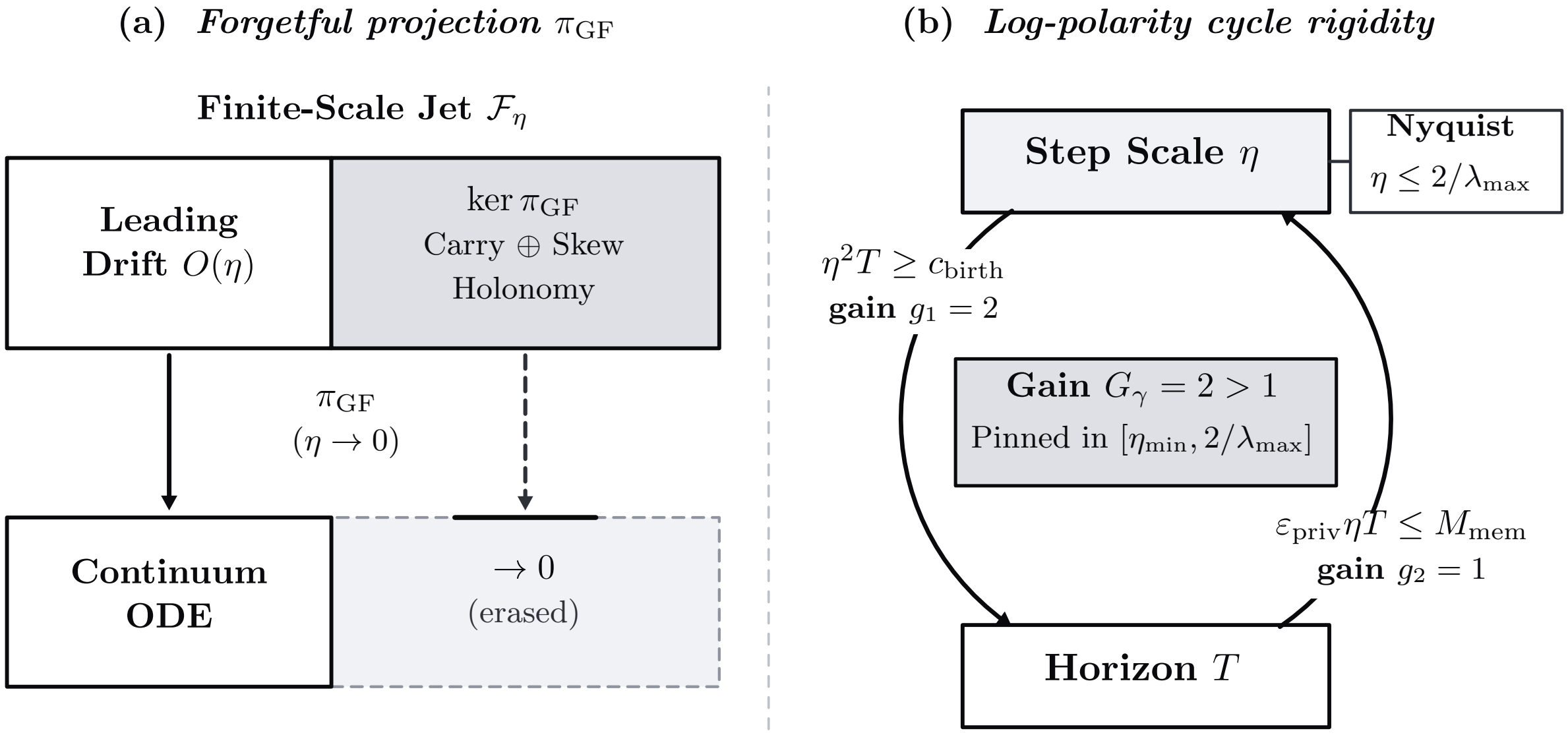
\begin{figure}[ht]
\centering
\resizebox{\textwidth}{!}{\input{figures/fig28_limit_purge_and_polarity_cycle.tex}}
\caption{Abelianization kernel and operating-polytope cycle (Theorem~\ref{thm:part5-carry-cochain-algebra}; Proposition~\ref{thm:part5-forgetful-projection-noncomm}; Chapter~\ref{sec:finite-operating-windows}): \textbf{(a)}~passing a finite-scale jet $\mathcal{F}_\eta$ through the abelianization projection $\pi_{\mathrm{GF}}$ ($\bmod\,\eta^2$ truncation) retains only leading $O(\eta)$ drift while crushing $\ker\pi_{\mathrm{GF}}$ (Carry $\oplus$ skew holonomy); \textbf{(b)}~the $2$-node gain-$2$ $(\eta, T)$ log-polarity cycle ($\eta^2 T \ge c_{\mathrm{birth}}$, $\varepsilon_{\mathrm{priv}}\eta T \le M_{\mathrm{mem}}$, capped by $\eta \le 2/\lambda_{\max}$) encloses a compact interior polytope (Theorems~\ref{thm:5-1-contagion} and~\ref{thm:part5-operating-window-triangle}).}
\label{fig:ch19-limit-purge-polarity}
\end{figure}

Proposition~\ref{thm:part5-forgetful-projection-noncomm} locates the exact boundary between classical and finite-scale dynamics. Away from $\Sigma$, the abelianization $\mathcal{P}_{\mathrm{lim}}$ agrees with $\mathcal{U}_\eta$ and recovers ordinary first-order tangent flow. On $\Sigma$---or on any $F_1$-invariant linear subspace $W \subset \mathbb{R}^P$ with $P_{W^\perp} F_2(\theta_0) \neq 0$, as in Example~\ref{ex:part5-holonomy-limit-erasure} at $W = \mathrm{span}\{e_1\}$---applying $\mathcal{P}_{\mathrm{lim}}$ first kills both the symmetric Carry channel and the skew holonomy channel inside $\ker\pi_{\mathrm{GF}}$, trapping trajectories permanently. Figure~\ref{fig:ch19-limit-purge-polarity} displays this kernel split alongside the log-tropical Operating Window Triangle developed in Chapter~\ref{sec:finite-operating-windows}. Full proofs appear in Appendix~\ref{app:proofs}.

%% file: figures/fig28_limit_purge_and_polarity_cycle.tex
\begingroup
\linespread{1.0}\selectfont\normalfont\normalsize
\setlength{\unitlength}{1pt}%
\setlength{\parindent}{0pt}%
\definecolor{ink}{rgb}{0.04,0.04,0.05}%
\definecolor{slate}{rgb}{0.18,0.19,0.22}%
\definecolor{muted}{rgb}{0.24,0.25,0.28}%
\providecommand{\partsc}[1]{}\renewcommand{\partsc}[1]{{\small\color{slate}P{\scriptsize\kern0.05em A\kern0.05em R\kern0.05em T}~#1}}%
\providecommand{\partch}[1]{}\renewcommand{\partch}[1]{{\scalebox{0.90}{\small\itshape\color{slate} #1}}}%
\providecommand{\partnm}[1]{}\renewcommand{\partnm}[1]{{\small\bfseries\color{ink} #1}}%
\providecommand{\ptitle}[2]{}\renewcommand{\ptitle}[2]{{\small\textbf{(#1)}\ \textit{#2}}}%
\providecommand{\flbl}[1]{}\renewcommand{\flbl}[1]{{\small #1}}%
\providecommand{\fbf}[1]{}\renewcommand{\fbf}[1]{{\small\bfseries #1}}%
\providecommand{\fit}[1]{}\renewcommand{\fit}[1]{{\scalebox{0.90}{\small\itshape\color{slate} #1}}}%
\providecommand{\axlbl}[1]{}\renewcommand{\axlbl}[1]{{\footnotesize\color{slate} #1}}%
\providecommand{\fsm}[1]{}\renewcommand{\fsm}[1]{{\footnotesize #1}}%
\providecommand{\fsmbf}[1]{}\renewcommand{\fsmbf}[1]{{\footnotesize\bfseries #1}}%
\vbox to 230.00bp{\hbox to 456.00bp{\color{ink}%
  \begin{picture}(456.00,230.00)(0,0)%
    \put(0,0){\includegraphics[width=456.00bp,height=230.00bp]{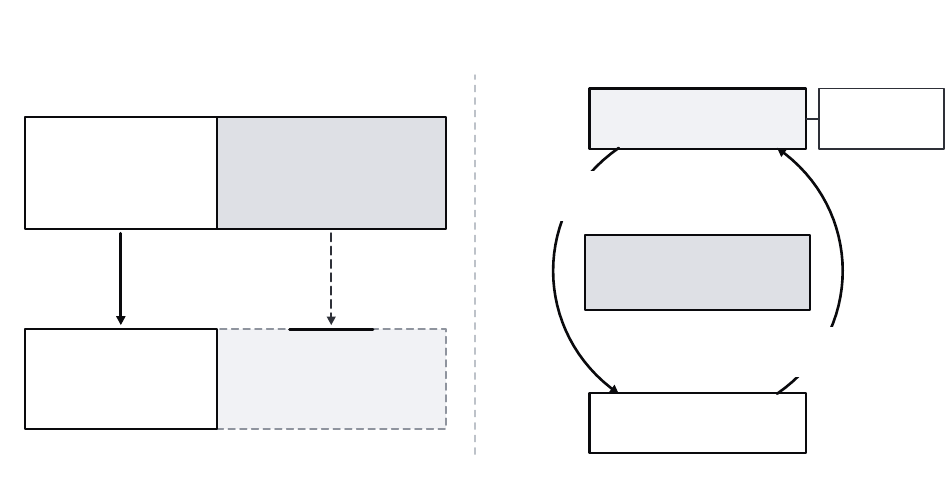}}%
    \put(6.00,210.00){\parbox{216.00bp}{\centering {\small\bfseries (a)\ \ {\itshape Forgetful projection $\pi_{\mathrm{GF}}$}}}}
    \put(23.00,185.00){\parbox{180.00bp}{\centering {\small\bfseries Finite-Scale Jet $\mathcal{F}_\eta$}}}
    \put(16.00,147.00){\parbox{84.00bp}{\centering {\small\bfseries Leading}\\[-1pt]{\small\bfseries Drift $O(\eta)$}}}
    \put(108.00,147.00){\parbox{102.00bp}{\centering {\small\bfseries $\ker\pi_{\mathrm{GF}}$}\\[-1pt]{\footnotesize Carry $\oplus$ Skew}\\[-1pt]{\footnotesize Holonomy}}}
    \put(69.50,96.00){\parbox{78.00bp}{\centering {\small\bfseries $\pi_{\mathrm{GF}}$}\\[-1pt]{\footnotesize ($\eta \to 0$)}}}
    \put(16.00,48.00){\parbox{84.00bp}{\centering {\small\bfseries Continuum}\\[-1pt]{\small\bfseries ODE}}}
    \put(111.00,48.00){\parbox{96.00bp}{\centering {\small\bfseries $\to 0$}\\[-1pt]{\footnotesize\color{slate}(erased)}}}
    \put(234.00,210.00){\parbox{216.00bp}{\centering {\small\bfseries (b)\ \ {\itshape Log-polarity cycle rigidity}}}}
    \put(286.00,173.00){\parbox{98.00bp}{\centering {\normalsize\bfseries Step Scale $\eta$}}}
    \put(286.00,27.00){\parbox{98.00bp}{\centering {\normalsize\bfseries Horizon $T$}}}
    \put(395.00,173.00){\parbox{56.00bp}{\centering {\footnotesize\bfseries Nyquist}\\[1pt]{\footnotesize $\eta \le 2/\lambda_{\max}$}}}
    \put(234.00,136.00){\parbox{72.00bp}{\centering {\small $\eta^2 T \ge c_{\mathrm{birth}}$}\\[-1pt]{\footnotesize\bfseries gain $g_1 = 2$}}}
    \put(366.00,61.00){\parbox{86.00bp}{\centering {\small $\varepsilon_{\mathrm{priv}}\eta T \le M_{\mathrm{mem}}$}\\[-1pt]{\footnotesize\bfseries gain $g_2 = 1$}}}
    \put(283.00,99.00){\parbox{104.00bp}{\centering {\small\bfseries Gain $G_\gamma = 2 > 1$}\\[1pt]{\footnotesize Pinned in $[\eta_{\min}, 2/\lambda_{\max}]$}}}%
  \end{picture}\hss}\vss}%
\endgroup

%% file: chapters/ch18_limit_purged_calculus/s03_discrete_l_evy_area.tex
\subsection{Schedule-Space Discrete Chen--Holonomy Duality}
\label{sec:contagion-levy}

In abelianized gradient flow ($\eta \to 0$), mini-batch ordering within an epoch disappears inside $\pi_{\mathrm{GF}}$ because addition in $(\mathbb{R}^P, +)$ commutes. At finite $\eta > 0$, multiplying an epoch of updates in the Carry cochain group $T^{(2)}$ (Definition~\ref{def:half-adder-group}; Theorem~\ref{thm:part5-carry-cochain-algebra}) pairs the Alexander--Whitney fan sum $C(g) = \sum_{j=2}^m (g \smile g)(0, j-1, j)$ directly with non-commuting vector fields: lifting $T^{(2)}$ from parameter increments $\mathbb{R}^P$ to \emph{batch-schedule vectors} $\mathbb{R}^M$ bridges the step-$2$ path signature to state-dependent SGD commutators in one exact identity.

\begin{definition}[Epoch Cumulative Carry and Discrete L\'evy Area]
\label{def:discrete-levy-area}
Let $g = (g_1, \dots, g_m)$ be an ordered sequence of finite-step vectors in $\mathbb{R}^d$ (either parameter increments or schedule weight vectors $\xi_j \in \mathbb{R}^M$). Write $S(g) := \sum_{i=1}^m g_i$ for the \emph{epoch sum} and $(\mathrm{rev}\,g)_i := g_{m+1-i}$ for the \emph{reversed epoch}. Multiplying $(g_1, 0) \star \dots \star (g_m, 0) = \bigl(S(g),\, C(g)\bigr)$ in $(T^{(2)}(\mathbb{R}^d), \star)$ (Definition~\ref{def:half-adder-group}) defines the \emph{cumulative epoch Carry} and \emph{Discrete L\'evy Area}:
\begin{align}
C(g) &\;:=\; \sum_{1 \le i < j \le m} g_i g_j^\top, \nonumber\\
A_{\mathrm{Levy}}(g) &\;:=\; \Skew\bigl(C(g)\bigr) \;=\; \frac{1}{2}\sum_{1 \le i < j \le m} \bigl(g_i g_j^\top - g_j g_i^\top\bigr).
\end{align}
\end{definition}

\begin{proposition}[Discrete L\'evy Area]
\label{thm:5-3-levy}
Under Definition~\ref{def:discrete-levy-area}:
\leavevmode
\begin{enumerate}[label=\textup{(\arabic*)},leftmargin=2em,itemsep=2pt]
  \item \emph{Exact $S_m$-permutation invariance of $\Sym$-Carry:} $\Sym(C(g)) = \frac{1}{2}\bigl(S(g)S(g)^\top - \sum_{i=1}^m g_i g_i^\top\bigr)$ depends only on the unordered multiset $\{g_1, \dots, g_m\}$ and is invariant under every permutation $\pi \in S_m$.
  \item \emph{Reversal antisymmetry and Strang cancellation:} Reversing batch order negates Discrete L\'evy Area identically, $A_{\mathrm{Levy}}(\mathrm{rev}\,g) = -A_{\mathrm{Levy}}(g)$, so forward--reverse averaging cancels it: $\frac{1}{2}\bigl(A_{\mathrm{Levy}}(g) + A_{\mathrm{Levy}}(\mathrm{rev}\,g)\bigr) = 0$.
  \item \emph{Adjacent-swap holonomy jump:} Swapping adjacent updates $(u, v) \mapsto (v, u)$ preserves $\Sym(u v^\top)$ while shifting $A_{\mathrm{Levy}}$ by $-2\,\Skew(u v^\top) \propto \eta^2$.
\end{enumerate}
\end{proposition}

Proposition~\ref{thm:5-3-levy} locates $100\%$ of step-$2$ path-signature order sensitivity inside the skew slot $A_{\mathrm{Levy}}(g)$, which is Frobenius-orthogonal to $\Sym$ ($\langle \Sym, \Skew\rangle_F = 0$). Applied to fixed increments in parameter space, $A_{\mathrm{Levy}}(g)$ resides purely in the virtual second slot of $T^{(2)}(\mathbb{R}^P)$ while the endpoint remains $\theta_0 + S(g)$. Applied instead in \emph{batch-schedule space} $\mathbb{R}^M$, the exact same half-adder product $\bigl(S(\xi),\, \Sym C(\xi) + A_{\mathrm{Levy}}(\xi)\bigr) \in T^{(2)}(\mathbb{R}^M)$ contracts directly against state-dependent vector fields on $\mathbb{R}^P$ to produce the actual parameter displacement $\theta_K(\xi) - \theta_0$.

Let $V_1, \dots, V_M : \mathbb{R}^P \to \mathbb{R}^P$ be arbitrary component vector fields, fix a base point $\theta_0 \in \mathbb{R}^P$ and reference linear operators $J_1(\theta_0), \dots, J_M(\theta_0) \in \mathbb{R}^{P \times P}$, and define the exact chord-secant residual $\delta^2 V_b(\theta_0; u) := V_b(\theta_0 + u) - V_b(\theta_0) - J_b(\theta_0) u$ and discrete Jacobian commutator
\[
  [V_a, V_b]_{\mathrm{J}}(\theta_0) \;:=\; J_b(\theta_0) V_a(\theta_0) - J_a(\theta_0) V_b(\theta_0).
\]
Given a batch-schedule sequence $\xi = (\xi_1, \dots, \xi_K) \subset \mathbb{R}^M$ ($K \ge 1$) with half-adder signature $\bigl(S(\xi),\, \Sym C(\xi) + A_{\mathrm{Levy}}(\xi)\bigr) \in T^{(2)}(\mathbb{R}^M)$, let $\theta_j := \theta_{j-1} + \sum_{b=1}^M \xi_{j,b} V_b(\theta_{j-1})$ ($j = 1, \dots, K$, $\Delta\theta_{j-1} := \theta_{j-1} - \theta_0$).

\begin{theorem}[Discrete Chen--Holonomy Duality]
\label{thm:part5-chen-holonomy-duality}
For any vector fields $V_a$, operators $J_b(\theta_0)$, and schedule $\xi$ defined above (with zero differentiability assumption):
\begin{equation}
  \label{eq:part5-chen-holonomy}
  \begin{aligned}
    \theta_K(\xi) - \theta_0
    &\;=\; \sum_{a=1}^M S(\xi)_a\,V_a(\theta_0)
     + \frac{1}{2}\sum_{a,b=1}^M \Sym\bigl(C(\xi)\bigr)_{ab}\,\bigl(J_b V_a + J_a V_b\bigr)(\theta_0) \\
    &\quad + \sum_{1 \le a < b \le M} A_{\mathrm{Levy}}(\xi)_{ab}\,[V_a, V_b]_{\mathrm{J}}(\theta_0)
     + R_{\ge 3}(\xi; \theta_0),
  \end{aligned}
\end{equation}
with exact closed-form remainder $R_{\ge 3}(\xi; \theta_0)$ given in Appendix~\ref{app:proofs}. In particular:
\leavevmode
\begin{enumerate}[label=\textup{(\arabic*)},leftmargin=2em,itemsep=2pt]
  \item \emph{Forward--reverse holonomy isolation:} By Proposition~\ref{thm:5-3-levy}\textup{(1)--(2)}, reversing the schedule cancels both $S(\xi)$ and $\Sym(C(\xi))$ identically:
  \[
    \theta_K(\xi) - \theta_K(\mathrm{rev}\,\xi)
    \;=\; 2\sum_{1 \le a < b \le M} A_{\mathrm{Levy}}(\xi)_{ab}\,[V_a, V_b]_{\mathrm{J}}(\theta_0)
    + \bigl(R_{\ge 3}(\xi; \theta_0) - R_{\ge 3}(\mathrm{rev}\,\xi; \theta_0)\bigr).
  \]
  \item \emph{Commuting and full-batch collapse:} The skew holonomy term vanishes identically whenever $[V_a, V_b]_{\mathrm{J}}(\theta_0) = 0$ for all $a < b$, whenever $K = 1$, or whenever all steps are collinear ($\xi_j = w_j v$ for a fixed $v \in \mathbb{R}^M$---in particular, full-batch $\xi_j = w_j \mathbf{1}_M$---forcing $A_{\mathrm{Levy}}(\xi) = 0$).
\end{enumerate}
\end{theorem}

In the linear specialization $V_a(\theta) = A_a \theta$ ($\delta^2 V_b \equiv 0$, $J_b = A_b$), the remainder $R_{\ge 3}(\xi; \theta_0)$ reduces purely to the degree-$\ge 3$ Chen sum, vanishing identically at $K \le 2$ and satisfying $R_{\ge 3} = O(\|\xi\|^3)$ on bounded schedule norms for $K \ge 3$; hence every two-stage linear epoch ($K = 2$) satisfies $\theta_2(\xi) - \theta_2(\mathrm{rev}\,\xi) = 2\sum_{a < b} A_{\mathrm{Levy}}(\xi)_{ab}\,[A_b, A_a]\theta_0$ identically.

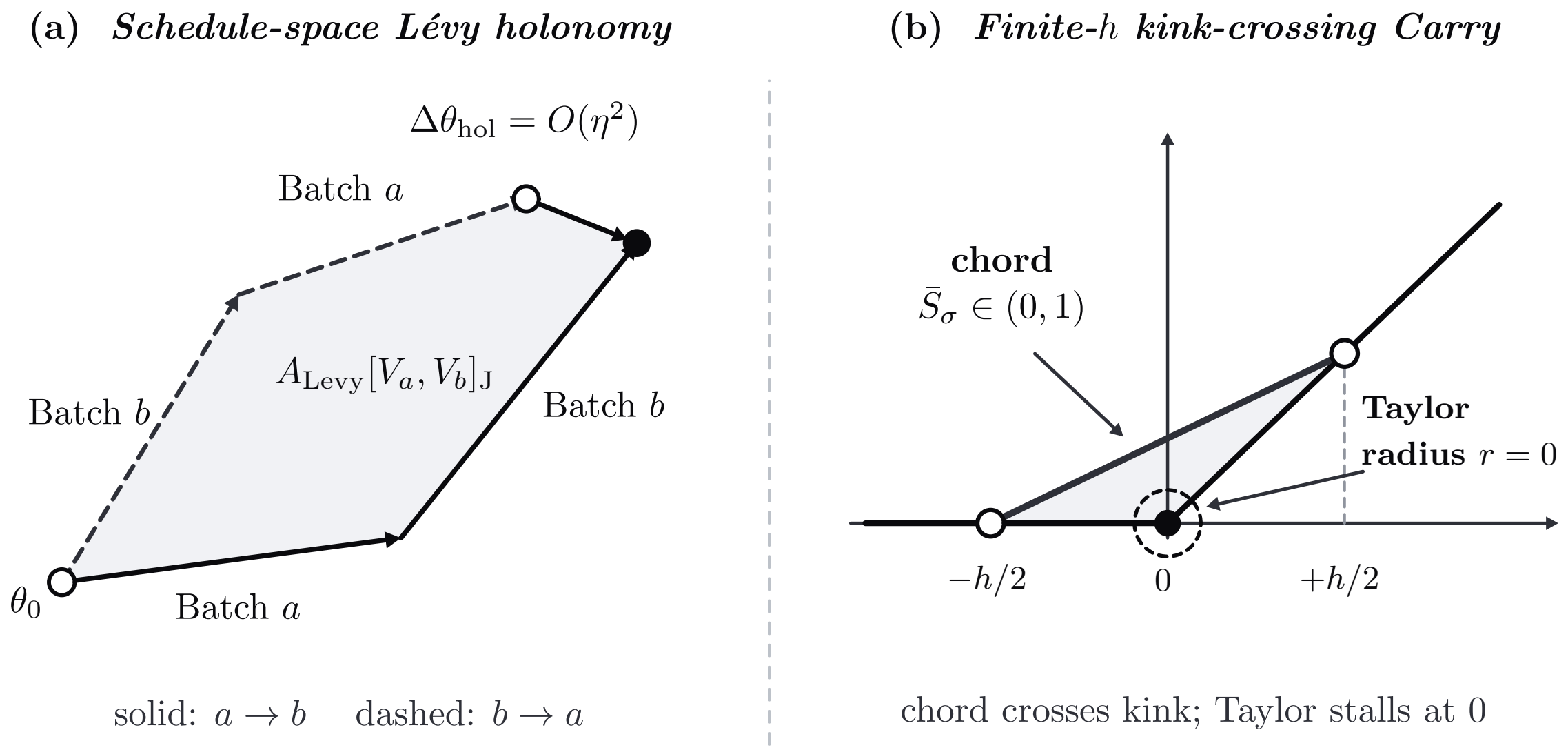
\begin{figure}[ht]
\centering
\resizebox{\textwidth}{!}{\input{figures/fig29_schedule_holonomy_and_kink_carry.tex}}
\caption{Finite-step holonomy and kink-crossing Carry (Theorem~\ref{thm:part5-chen-holonomy-duality}; Propositions~\ref{thm:5-4-kink} and~\ref{thm:3-6-separation}): \textbf{(a)}~reversing two non-commuting mini-batches ($a \to b$ vs.\ $b \to a$) encloses a schedule-space L\'evy holonomy loop $A_{\mathrm{Levy}}[V_a, V_b]_{\mathrm{J}}$ producing an $O(\eta^2)$ endpoint gap $\Delta\theta_{\mathrm{hol}}$; \textbf{(b)}~a finite-$h$ chord secant $\bar{S}_\sigma \in (0, 1)$ straddles a piecewise-affine $\JMk{3}$ kink at $z = 0$ cleanly, whereas a local $C^{1,1}$ Taylor expansion collapses to radius $r = 0$.}
\label{fig:ch20-holonomy-and-kink-carry}
\end{figure}

Equation~\eqref{eq:part5-chen-holonomy} unifies four previously separated constructions across Book~I (Parts~I, III, and~IV) and Book~II as distinct cross-sections of one pairing $A_{\mathrm{Levy}}(\xi) \cdot [V_a, V_b]_{\mathrm{J}}$:
\begin{itemize}[leftmargin=1.8em,itemsep=2pt]
  \item \emph{Schedule-space signature:} Proposition~\ref{thm:5-3-levy}'s half-adder signature $(S(\xi), C(\xi)) \in T^{(2)}(\mathbb{R}^M)$ supplies the schedule-space skew coefficient $A_{\mathrm{Levy}}(\xi)$ while isolating order-invariant curvature in $\Sym(C(\xi))$.
  \item \emph{Linear two-step reversal:} Example~\ref{ex:part5-holonomy-limit-erasure} sets $M = K = 2$, $V_a(\theta) = -A_a\theta$, $\xi_1 = (\eta, 0)^\top$, $\xi_2 = (0, \eta)^\top$, giving $A_{\mathrm{Levy}}(\xi)_{12} = \frac{1}{2}\eta^2$, $R_{\ge 3} \equiv 0$, and $\theta_2(\xi) - \theta_2(\mathrm{rev}\,\xi) = \eta^2(A_2 A_1 - A_1 A_2)\theta_0 = 2\eta^2(SK - KS)\theta_0$.
  \item \emph{Nonlinear saddle escape:} Chapter~\ref{sec:hyperbolic-coupled-chapter}'s skew holonomy saddle escape (Theorem~\ref{thm:ch12-holonomy-saddle-escape}) drives rank birth from symmetric saddles precisely along the same non-commuting two-batch channel.
  \item \emph{Epoch-partition macro-step:} Chapter~\ref{sec:antilazy-ratchet-metric}'s epoch-partition commutator $\mathcal{R}_{\mathrm{comm},\mathrm{blk}}(\theta_e)$ in~\eqref{eq:epoch-macro-step} corresponds directly to $V_a(\theta) = -\frac{1}{N}\tilde{g}_{\mathrm{blk},a}(\theta)$ and $\xi_{j,a} = \eta_{\mathrm{blk}}^{\mathrm{ep}}\mathbf{1}_{a \in \mathcal{B}_{e,j}}$ ($S(\xi)_a = \eta_{\mathrm{blk}}^{\mathrm{ep}}$), so $\mathcal{R}_{\mathrm{comm},\mathrm{blk}}(\theta_e)$ equals the sum of the $\Sym(C(\xi))$, $A_{\mathrm{Levy}}(\xi)$, and $R_{\ge 3}$ slots of~\eqref{eq:part5-chen-holonomy}, with $A_{\mathrm{Levy}}(\xi)_{ab} = \frac{1}{2}(\eta_{\mathrm{blk}}^{\mathrm{ep}})^2\operatorname{sgn}(j - i)$ for $a \in \mathcal{B}_{e,i}$ and $b \in \mathcal{B}_{e,j}$.
\end{itemize}
Sending $\eta \to 0$ scales $A_{\mathrm{Levy}}(\xi) = O(\eta^2)$ relative to $S(\xi) = O(\eta)$, collapsing $A_{\mathrm{Levy}} / \|S\| = O(\eta) \to 0$ and erasing batch-order holonomy across all three settings simultaneously. Figure~\ref{fig:ch20-holonomy-and-kink-carry} pairs this schedule-space holonomy loop with the finite-$h$ kink-crossing secant Carry analyzed in Section~\ref{sec:contagion-kink}.

\begin{remark}
On $\mathbb{R}^2$, orthogonal schedule vectors $\xi_1 = (-\eta, 0)^\top$ and $\xi_2 = (0, -\eta)^\top$ yield order-invariant sum $S(\xi) = (-\eta, -\eta)^\top$, symmetric Carry $\Sym(C(\xi)) = \frac{1}{2}\eta^2\bigl(\begin{smallmatrix}0&1\\1&0\end{smallmatrix}\bigr)$, and L\'evy area $A_{\mathrm{Levy}}(\xi_1, \xi_2) = -A_{\mathrm{Levy}}(\xi_2, \xi_1) = \frac{1}{2}\eta^2\bigl(\begin{smallmatrix}0&1\\-1&0\end{smallmatrix}\bigr)$---comparable to $S(\xi)$ at $\eta = O(1)$, yet vanishing relative to $S(\xi)$ as $\eta \to 0$.
\end{remark}

%% file: figures/fig29_schedule_holonomy_and_kink_carry.tex
\begingroup
\linespread{1.0}\selectfont\normalfont\normalsize
\setlength{\unitlength}{1pt}%
\setlength{\parindent}{0pt}%
\definecolor{ink}{rgb}{0.04,0.04,0.05}%
\definecolor{slate}{rgb}{0.18,0.19,0.22}%
\definecolor{muted}{rgb}{0.24,0.25,0.28}%
\providecommand{\partsc}[1]{}\renewcommand{\partsc}[1]{{\small\color{slate}P{\scriptsize\kern0.05em A\kern0.05em R\kern0.05em T}~#1}}%
\providecommand{\partch}[1]{}\renewcommand{\partch}[1]{{\scalebox{0.90}{\small\itshape\color{slate} #1}}}%
\providecommand{\partnm}[1]{}\renewcommand{\partnm}[1]{{\small\bfseries\color{ink} #1}}%
\providecommand{\ptitle}[2]{}\renewcommand{\ptitle}[2]{{\small\textbf{(#1)}\ \textit{#2}}}%
\providecommand{\flbl}[1]{}\renewcommand{\flbl}[1]{{\small #1}}%
\providecommand{\fbf}[1]{}\renewcommand{\fbf}[1]{{\small\bfseries #1}}%
\providecommand{\fit}[1]{}\renewcommand{\fit}[1]{{\scalebox{0.90}{\small\itshape\color{slate} #1}}}%
\providecommand{\axlbl}[1]{}\renewcommand{\axlbl}[1]{{\footnotesize\color{slate} #1}}%
\providecommand{\fsm}[1]{}\renewcommand{\fsm}[1]{{\footnotesize #1}}%
\providecommand{\fsmbf}[1]{}\renewcommand{\fsmbf}[1]{{\footnotesize\bfseries #1}}%
\vbox to 224.00bp{\hbox to 456.00bp{\color{ink}%
  \begin{picture}(456.00,224.00)(0,0)%
    \put(0,0){\includegraphics[width=456.00bp,height=224.00bp]{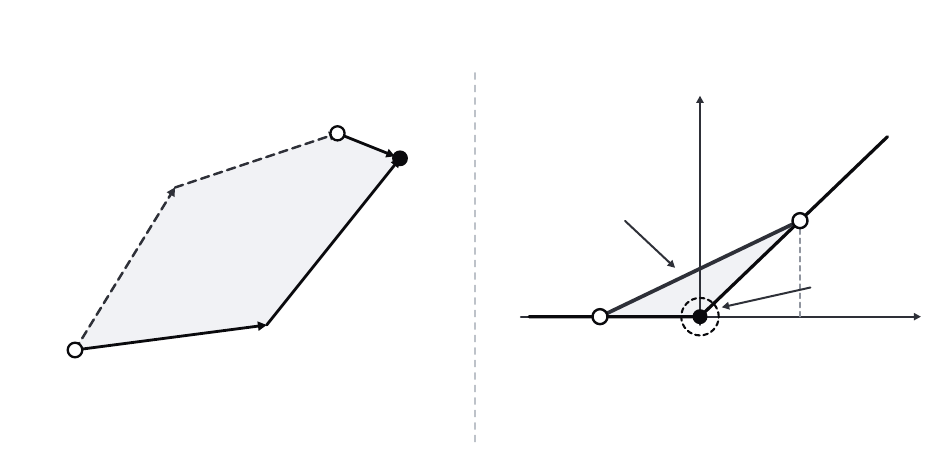}}%
    \put(6.00,204.00){\parbox{216.00bp}{\centering {\small\bfseries (a)\ \ {\itshape Schedule-space L\'evy holonomy}}}}
    \put(5.00,48.00){\parbox{26.00bp}{\raggedleft {\small $\theta_0$}}}
    \put(56.00,47.00){\parbox{56.00bp}{\centering {\small Batch $a$}}}
    \put(167.00,102.00){\parbox{42.00bp}{\raggedright {\small Batch $b$}}}
    \put(12.00,100.00){\parbox{48.00bp}{\raggedleft {\small Batch $b$}}}
    \put(84.00,161.00){\parbox{56.00bp}{\centering {\small Batch $a$}}}
    \put(76.00,110.00){\parbox{96.00bp}{\centering {\small\bfseries $A_{\mathrm{Levy}}[V_a, V_b]_{\mathrm{J}}$}}}
    \put(108.00,179.00){\parbox{108.00bp}{\centering {\small\bfseries $\Delta\theta_{\mathrm{hol}} = O(\eta^2)$}}}
    \put(9.00,18.00){\parbox{210.00bp}{\centering {\small\color{slate}solid: $a \to b$ \quad dashed: $b \to a$}}}
    \put(236.00,204.00){\parbox{216.00bp}{\centering {\small\bfseries (b)\ \ {\itshape Finite-$h$ kink-crossing Carry}}}}
    \put(268.00,54.00){\parbox{40.00bp}{\centering {\footnotesize $-h/2$}}}
    \put(326.00,54.00){\parbox{20.00bp}{\centering {\footnotesize $0$}}}
    \put(364.00,54.00){\parbox{40.00bp}{\centering {\footnotesize $+h/2$}}}
    \put(247.00,134.00){\parbox{90.00bp}{\centering {\small\bfseries chord}\\[-1pt]{\small\bfseries $\bar{S}_\sigma \in (0, 1)$}}}
    \put(390.00,95.00){\parbox{62.00bp}{\raggedright {\footnotesize\bfseries Taylor}\\[-1pt]{\footnotesize\bfseries radius $r = 0$}}}
    \put(237.00,18.00){\parbox{214.00bp}{\centering {\small\color{slate}chord crosses kink; Taylor stalls at $0$}}}%
  \end{picture}\hss}\vss}%
\endgroup

%% file: chapters/ch18_limit_purged_calculus/s04_kink_crossing_carry.tex
\subsection{Kink-Crossing Carry and Compositional Taylor Collapse}
\label{sec:contagion-kink}
\label{sec:contagion-witness}

In infinitesimal calculus, the kink $z = 0$ of the canonical unit-ramp map $\phi_+(z) := \max(z, 0) \in \JMk{3}$ (any two-slope piecewise-affine kink decomposes as $\alpha z + \beta + \Delta s\,\phi_+(z - z_*)$) has measure zero: $\phi_+'(z) \in \{0, 1\}$ and $\phi_+''(z) = 0$ almost everywhere. Yet piecewise-affine compositions exhibit fractional gate interpolation and localized second-jet splitting across finite transitions, while even smooth $C^{1,1}$ Taylor remainders collapse rapidly across depth. Pairing the exact kink-crossing switching kernel (Proposition~\ref{thm:5-4-kink}) with zero-radius Taylor collapse (Proposition~\ref{thm:3-6-separation}) and compositional depth-$L$ amplification (Corollary~\ref{cor:part5-compositional-taylor-collapse}) exposes why exact chord-secant Carry (Theorems~\ref{thm:2-1}--\ref{thm:2-2}) must replace local Taylor remainders at every layer.

For $\phi_+(z) := \max(z, 0)$, define the exact chord secant $S_{\phi_+}(z_0, z_1) := \bigl(\phi_+(z_1) - \phi_+(z_0)\bigr)/(z_1 - z_0)$ ($z_0 \neq z_1$) and the centered second difference $\Delta^2_\delta\phi_+(z) := \phi_+(z + \delta) - 2\,\phi_+(z) + \phi_+(z - \delta) = \Delta_\delta^{(2)}\phi_+(z - \delta)$ for $\delta > 0$.

\begin{proposition}[Kink-Crossing Switching Carry]
\label{thm:5-4-kink}
For $\phi_+(z) = \max(z, 0)$ and every finite step scale $\delta > 0$:
\leavevmode
\begin{enumerate}[label=\textup{(\arabic*)},leftmargin=2em,itemsep=2pt]
  \item \emph{Interior fractional secant gate:} Whenever a step straddles the kink ($z_0 < 0 < z_1$), $S_{\phi_+}(z_0, z_1) = z_1 / (z_1 - z_0) \in (0, 1)$ sweeps the open unit interval, realizing intermediate gates absent from $\{0, 1\}$.
  \item \emph{Exact hat switching Carry:} For all $z \in \mathbb{R}$, $\Delta^2_\delta\phi_+(z) = \max(\delta - |z|, 0)$ identically.
  \item \emph{Kink-crossing equivalence:} $\Delta^2_\delta\phi_+(z) > 0$ if and only if $|z| < \delta$, i.e.\ if and only if the stencil $z \pm \delta$ crosses the kink at $0$.
\end{enumerate}
\end{proposition}

Sending $\delta \to 0$ collapses both the band width $2\delta$ and peak amplitude $\delta$ of $\Delta^2_\delta\phi_+$ to zero (Figure~\ref{fig:infogeo-contagion}\textup{(b)}). Unlike pointwise almost-everywhere derivatives ($\phi_+'' = 0$ a.e.) and Schwartz distributional curvature ($\phi_+'' = \delta_0$)---which yield finite numbers only after continuous test-function integration---the discrete second difference $\Delta^2_\delta\phi_+(z) = \max(\delta - |z|, 0)$ realizes the tent-kernel pairing directly at a single deterministic finite step $\delta > 0$ without continuous smearing. Conservative set-valued fields for nonsmooth differentiation \cite{bolte2021conservative} formalize infinitesimal Clarke subdifferential chains \cite{clarke1983optimization} across kinks; Kink-Crossing Carry resolves the exact $\delta$-scale switching band $|z| < \delta$ and fractional secants $S_{\phi_+}(z_0, z_1) \in (0, 1)$ directly.

What happens when a proof avoids $N \to \infty$ and $m \to \infty$, yet inserts even one microscopic $C^{1,1}$ kink remainder or cubic Taylor remainder $M r^3$ into a descent chain? A local Taylor expansion trades exact global algebra for an error term that stays bounded only inside a shrinking trust radius. At a kink no positive radius is small enough, and across serially coupled high-curvature layers each link contracts the certified radius further, turning a bounded-step guarantee into an exponential horizon blow-up. Fix positive constants $\alpha, M, \Delta > 0$ comparing a quadratic Part~B gain $\alpha r^2$ against a cubic Taylor remainder $M r^3$ at scale $r > 0$. Consider a chain of $d \ge 1$ serially coupled links with scales $r_0, \dots, r_d > 0$ and a positive reference scale $R_{\mathrm{ref}} > 0$ (canonically $R_{\mathrm{ref}} = 1$) in the high-curvature regime $M R_{\mathrm{ref}} > \alpha$ ($M > \alpha$ at $R_{\mathrm{ref}} = 1$), where each link contracts by $r_{k+1} \le \bigl(\alpha / (M R_{\mathrm{ref}})\bigr) r_k$ ($0 \le k < d$), giving $r_d \le \bigl(\alpha / (M R_{\mathrm{ref}})\bigr)^d r_0$ (or supplied directly as the cumulative hypothesis).

\begin{proposition}[Discrete--Continuous Separation]
\label{thm:3-6-separation}
Under the kink and serial-link setup above:
\leavevmode
\begin{enumerate}[label=\textup{(\arabic*)},leftmargin=2em,itemsep=2pt]
  \item \emph{Unit-kink zero-radius collapse:} For $\phi_+(z) = \max(z, 0)$ and every $a \in \mathbb{R}$, $M \ge 0$, and $\delta > 0$, some $z \in [-\delta, \delta]$ satisfies $|\phi_+(z) - a z| > M z^2$. Thus the maximal certified $C^{1,1}$ quadratic-majorizer radius $r_{\max} := \sup\{\delta \ge 0 : \exists a, M,\ \forall |z| \le \delta,\ |\phi_+(z) - a z| \le M z^2\}$ collapses to $r_{\max} = 0$ at kinks, whereas exact chord secants (Theorem~\ref{thm:2-1}) hold globally ($r_{\max} = +\infty$).
  \item \emph{Single-link cubic cap:} Requiring net gain $\alpha r^2 - M r^3 > 0$ enforces $r < \alpha / M$, pushing every horizon $T \ge \Delta / (\alpha r^2)$ past $T > \Delta M^2 / \alpha^3$.
  \item \emph{Exponential $d$-link cascade:} Under $r_d \le \bigl(\alpha / (M R_{\mathrm{ref}})\bigr)^d r_0$ with $M R_{\mathrm{ref}} > \alpha$ (reducing to $(\alpha / M)^d r_0$ and $M > \alpha$ at unit reference scale $R_{\mathrm{ref}} = 1$), every horizon $T_d \ge \Delta / (\alpha r_d^2)$ blows up with $(M R_{\mathrm{ref}}/\alpha)^{2d} > 1$ as
  \begin{equation}
    T_d \;\ge\; \frac{\Delta}{\alpha r_0^2}\!\left(\frac{M R_{\mathrm{ref}}}{\alpha}\right)^{\!2d}
    \;\Bigl(=\; \frac{\Delta}{\alpha r_0^2}\!\left(\frac{M}{\alpha}\right)^{\!2d}\text{ at } R_{\mathrm{ref}} = 1\Bigr).
  \end{equation}
  \item \emph{Remainder-free discrete scale invariance:} When exact finite-difference identities eliminate the Taylor remainder ($M = 0$), net gain $\alpha r^2 > 0$ holds at every $r_0 > 0$, certifying $T = \Delta / (\alpha r_0^2)$ independently of $d$.
\end{enumerate}
\end{proposition}

The exponential cascade of Proposition~\ref{thm:3-6-separation}\textup{(3)} is not merely an artifact of assuming $r_{k+1} \le (\alpha / (M R_{\mathrm{ref}})) r_k$ abstractly: composing $L$ smooth nonlinear layers endogenously multiplies their Lipschitz and curvature factors into an exponentially growing $C^{1,1}$ Taylor remainder constant $\widetilde{K}_L$.

Let $\Phi_L := f_L \circ \cdots \circ f_1$ be a depth-$L$ composition ($L \ge 1$) of $C^1$ layer maps $f_\ell : \mathbb{R}^{m_{\ell-1}} \to \mathbb{R}^{m_\ell}$ satisfying $\|f_\ell(y) - f_\ell(x)\|_2 \le G_\ell \|y - x\|_2$ ($G_\ell > 0$) and $\|f_\ell(y) - f_\ell(x) - Df_\ell(x)(y - x)\|_2 \le K_\ell \|y - x\|_2^2$ ($K_\ell \ge 0$) for all $x, y \in \mathbb{R}^{m_{\ell-1}}$. Set $\Lambda_\ell := \prod_{j=1}^\ell G_j$ (empty product $1$) and
\[
  \widetilde{K}_L \;:=\; \sum_{j=1}^L \Bigl(\prod_{s=j+1}^L G_s\Bigr)\,K_j\,\Lambda_{j-1}^2.
\]

\begin{corollary}[Compositional Depth-$L$ Taylor Remainder Amplification vs.\ Global Secant Carry]
\label{cor:part5-compositional-taylor-collapse}
Under the layer bounds above, $\Phi_L$ is $\Lambda_L$-Lipschitz and satisfies $\|\Phi_L(x + u) - \Phi_L(x) - D\Phi_L(x) u\|_2 \le \widetilde{K}_L \|u\|_2^2$ for all $x, u \in \mathbb{R}^{m_0}$. In particular:
\leavevmode
\begin{enumerate}[label=\textup{(\arabic*)},leftmargin=2em,itemsep=2pt]
  \item \emph{Geometric trust-radius collapse:} Whenever $G_\ell \ge G > 1$ and $K_\ell \ge K > 0$ for all $\ell \in [L]$, one has $\widetilde{K}_L \ge K G^{L-1}\frac{G^L - 1}{G - 1} \ge K G^{2(L-1)}$, so $\alpha r_L^2 - \widetilde{K}_L r_L^3 > 0$ enforces $r_L < \alpha / \widetilde{K}_L \le \alpha / (K G^{2(L-1)})$ and every horizon $T_L \ge \Delta / (\alpha r_L^2)$ satisfies
  \[
    T_L \;>\; \frac{\Delta\,\widetilde{K}_L^2}{\alpha^3} \;\ge\; \frac{\Delta K^2}{\alpha^3}\,G^{4(L-1)}.
  \]
  \item \emph{Ex-post chord secants versus ex-ante gradient-step Carry:} Iterated parallelogram chord-secant decompositions (Theorems~\ref{thm:2-1}--\ref{thm:2-2}) yield an exact ex-post two-point secant $S_\Phi(\theta_{t+1}, \theta_t)$ eliminating pointwise kink non-differentiability ($K_\ell = +\infty$) with zero remainder ($M \equiv 0$) at every depth $L \ge 1$ and finite step radius $r_0 > 0$, while an $L_\sigma$-Lipschitz activation admits finite-stencil symmetric-secant Lipschitz regularity $L_{\bar{S}} = L_\sigma / h$. By contrast, along any depth-$L$ chain with norm-bounded layerwise chord operators $S_{\Phi_L} = S_{f_L}\cdots S_{f_1}$ ($\|S_{f_s}\|_{\mathrm{op}} \le G_s$, e.g.\ diagonal activation chords $\mathrm{diag}(s_{s,j})A_s$ with $|s_{s,j}| \le L_\sigma$ and $G_s = L_\sigma\|A_s\|_{\mathrm{op}}$), an ex-ante step $\Delta\theta_t = -\eta g_t$ using a factored backward operator $J_{\mathrm{back}}(\theta_t) = J_L\cdots J_1$ carries the exact mismatch
  \[
    \Phi_L(\theta_{t+1}) - \Phi_L(\theta_t)
    \;=\; J_{\mathrm{back}}(\theta_t)(-\eta g_t) + r_t,
    \qquad
    r_t \;:=\; \bigl(S_{\Phi_L}(\theta_{t+1}, \theta_t) - J_{\mathrm{back}}(\theta_t)\bigr)(-\eta g_t),
  \]
  whose telescoping expansion across layers $\ell \in [L]$ retains the finite downstream Lipschitz factors $\Lambda_{\ell+1:L} := \prod_{s=\ell+1}^L G_s$.
\end{enumerate}
\end{corollary}

Here $\alpha r_L^2 - \widetilde{K}_L r_L^3 > 0$ is equivalent to the relative linearization condition $\widetilde{K}_L r_L^2 < \alpha r_L$ matching Proposition~\ref{thm:3-6-separation}\textup{(2)}. Even at unit Lipschitz growth $G = 1$, one still incurs $\widetilde{K}_L \ge L K$ and $T_L > \Delta L^2 K^2 / \alpha^3$, while at any piecewise-affine $\JMk{3}$ kink $K_\ell = +\infty$ collapses $r_{\max} = 0$ already at $L = 1$ (Proposition~\ref{thm:3-6-separation}\textup{(1)}). Concretely, at $\alpha = 1$, $M = 100$, and $\Delta = r_0 = R_{\mathrm{ref}} = 1$, one cubic Taylor link pushes the step bound past $10^4$, and $d = 3$ links inflate $T_3 \ge 10^{12}$. Ex-post chord secants (Theorems~\ref{thm:2-1}--\ref{thm:2-2}) eliminate pointwise $K_\ell = +\infty$ kinks exactly ($M \equiv 0$) at the finite-stencil scale $L_\sigma / h$, while keeping the finite multi-layer mismatch factor $\Lambda_{\ell+1:L}$ of ex-ante backward-operator steps explicit. Chapter~\ref{sec:finite-operating-windows} next develops the second general structure of \emph{Scale-Native Analysis}: finite operating polytopes in log-tropical coordinates and single-cutoff ratio separation.

%% file: chapters/ch18b_finite_operating_windows/index.tex
\section{Finite Operating Polytopes}
\label{sec:finite-operating-windows}

Chapter~\ref{sec:contagion-infinity} developed the first algebraic structure of \emph{Scale-Native Analysis}: step-$2$ Carry cochains and Chen--Holonomy duality. This chapter establishes the second structure: \emph{Finite Operating Polytopes}. Lifting positive scale variables $x_i > 0$ into log-tropical coordinates $u_i := \log x_i$ turns power-law stability, birth, and memorization inequalities into linear half-spaces enclosing a polyhedron $P = \{u : |Au| \le B,\; Cu \le D\}$. Compactness of $P$ is governed directly by its Farkas \emph{recession cone} $\mathrm{rec}(P) = \ker A \cap \{C v \le 0\}$: whenever $\mathrm{rec}(P) = \{0\}$, every feasible operating tuple $(\eta, T)$ stays trapped inside a bounded interior polytope, while classical asymptotic regimes (gradient flow, NTK, mean-field, and Neural-ODE) appear as \emph{tropical boundary degenerations} obtained by deleting a polytope wall to open an unbounded ray in $\mathrm{rec}(P)$. Section~\ref{sec:contagion-laws} constructs the log-tropical graph calculus, recession-cone duality, and the Operating Window Triangle, and Section~\ref{sec:part5-finite-window-sep} establishes the dual activation- and margin-cutoff window separating single-cutoff finite ratios from asymptotic vanishing.

\input{chapters/ch18_limit_purged_calculus/s02_finite_core_separation}

\subsection{Single-Cutoff Finite-Window Ratio Separation}
\label{sec:part5-finite-window-sep}

Alongside scaling walls in $(\log\eta, \log T, \log m, \log L)$, finite-scale analysis enforces a parallel cutoff window on activation tails and loss margins. Unpacking $\lim_{R \to \infty}\varphi(R) = 0$ into a qualitative quantifier clause removes the symbol $\lim$ without certifying any concrete finite scale. Proposition~\ref{thm:part5-finite-window-separation} proves that infinite-far vanishing is \emph{neither sufficient nor necessary} for finite-window closure.

Fix finite constants $Z_{\mathrm{tail}} \ge 0$, $\kappa_k > 0$, $c > 0$, and $\varepsilon_{\mathrm{goal}} > 0$. For any cutoffs $Z_{\mathrm{cut}} \ge Z_{\mathrm{tail}}$ and $M_{\mathrm{cap}} \in \mathbb{R}$, set $\varepsilon_\infty := c\,\kappa_k > 0$ and define the non-increasing floor-shifted profiles $\varphi_\infty(R) := \varepsilon_\infty + \max(Z_{\mathrm{cut}} - R, 0)$ on $[Z_{\mathrm{tail}}, \infty)$ and $\psi_\infty(m) := \varepsilon_{\mathrm{goal}} + \max(M_{\mathrm{cap}} - m, 0)$ on $\mathbb{R}$.

\begin{proposition}[Finite-Window Ratio Separation vs.\ Asymptotic Vanishing]
\label{thm:part5-finite-window-separation}
Under the constants and profiles $\varphi_\infty, \psi_\infty$ defined above:
\leavevmode
\begin{enumerate}[label=\textup{(\arabic*)},leftmargin=2em,itemsep=2pt]
  \item \emph{Non-sufficiency of asymptotic vanishing:}
  \begin{itemize}[leftmargin=1.5em,itemsep=1pt,topsep=2pt]
    \item For every $Z_{\max} \ge Z_{\mathrm{tail}}$, some strictly positive, non-increasing $\varphi : [Z_{\mathrm{tail}}, \infty) \to (0, \infty)$ satisfies $\forall\varepsilon > 0\,\exists R_0 \ge Z_{\mathrm{tail}}\,\forall R \ge R_0,\ \varphi(R) \le \varepsilon$, yet $\varphi(R) \ge \varphi(Z_{\max}) = 2 c\,\kappa_k > c\,\kappa_k$ across $[Z_{\mathrm{tail}}, Z_{\max}]$.
    \item For every $M_{\max} \in \mathbb{R}$, some strictly positive, non-increasing $\psi : \mathbb{R} \to (0, \infty)$ satisfies $\forall\varepsilon > 0\,\exists M_0 \in \mathbb{R}\,\forall m \ge M_0,\ \psi(m) \le \varepsilon$, yet $\psi(m) = 2\varepsilon_{\mathrm{goal}} > \varepsilon_{\mathrm{goal}}$ for all $m \le M_{\max}$.
  \end{itemize}
  \item \emph{Non-necessity of asymptotic vanishing:}
  \begin{itemize}[leftmargin=1.5em,itemsep=1pt,topsep=2pt]
    \item Although $\varphi_\infty(R) = \varepsilon_\infty > 0$ for all $R \ge Z_{\mathrm{cut}}$, $|\Delta_h^{(k)}\sigma(z)| \le \varphi_\infty(|z|)$ ($|z| \ge Z_{\mathrm{tail}}$) enforces $|\Delta_h^{(k)}\sigma(z)| \le c\,\kappa_k$ on all $|z| \ge Z_{\mathrm{cut}}$.
    \item Although $\psi_\infty(m) = \varepsilon_{\mathrm{goal}} > 0$ for all $m \ge M_{\mathrm{cap}}$, $\|\nabla\mathcal{L}(z)\|_2^2 \le \psi_\infty(\mathrm{margin}(z))$ enforces $\|\nabla\mathcal{L}(z)\|_2^2 \le \varepsilon_{\mathrm{goal}}$ whenever $\mathrm{margin}(z) \ge M_{\mathrm{cap}}$.
  \end{itemize}
\end{enumerate}
\end{proposition}

In~(1), qualitative limits at $+\infty$ certify zero finite-window silencing or quenching on any prescribed interval $[Z_{\mathrm{tail}}, Z_{\max}]$ or $(-\infty, M_{\max}]$. Conversely, for arbitrary non-increasing profiles $\varphi$ and $\psi_{\mathrm{quench}}$, single-cutoff inequalities $\varphi(Z_{\mathrm{cut}}) \le c\,\kappa_k$ and $\psi_{\mathrm{quench}}(M_{\mathrm{cap}}) \le \varepsilon_{\mathrm{goal}}$ suffice for every fixed-accuracy closure (e.g.\ Theorem~\ref{prop:ch10-deep-closure-phase} and Proposition~\ref{prop:ch13-exponential-vs-quadratic}\textup{(2)}), while computable moduli $Z_{\mathrm{cut}}(\varepsilon_{\mathrm{cut}})$ and $M_*(\varepsilon_{\mathrm{cap}})$ (in the constructive spirit of Kohlenbach's proof mining~\cite{kohlenbach2008proofmining}) supply those cutoffs across arbitrary $\varepsilon_{\mathrm{goal}}$ families (Propositions~\ref{rem:ch7-forward-diff-witnesses} and~\ref{prop:ch13-exponential-vs-quadratic}). Replacing qualitative tail limits with single-cutoff inequalities (Definitions~\ref{def:intro-jet-mother}\textup{(3)} and~\ref{def:bregman-margin-loss-class}\textup{(iii)}) thus keeps the core axioms anchored strictly inside finite operating windows. Chapter~\ref{sec:part5-scale-native-positioning} next develops the final two algebraic structures of \emph{Scale-Native Analysis}---split-Borel--Schur algebra and causal cone compression semigroups over arbitrary ordered fields---and unifies all four pillars with the neural generalization theory of Book~I.

%% file: chapters/ch18_limit_purged_calculus/s02_finite_core_separation.tex
\subsection{Log-Tropical Operating Polytopes and Recession Cones}
\label{sec:contagion-laws}

Proposition~\ref{thm:part5-forgetful-projection-noncomm} showed that dropping $\ker\pi_{\mathrm{GF}}$ erases the second-order Carry and holonomy engines of learning, while keeping them alive requires finite step size $\eta > 0$, finite width $m < \infty$, and finite depth $L < \infty$. In linear coordinates, constraints such as $\eta T = \Theta(1)$ or $m(\Delta w)^2 = \Theta(1)$ trace curved hyperbolas where $x_i \to 0$ looks unrelated to $x_i \to \infty$. Lifting positive variables $x_i \in (0, \infty)$ to log-tropical coordinates $u_i := \log x_i \in \mathbb{R}$ linearizes power-law constraints into directed polarity edges forming a polyhedron $P$, mapping both $x_i \to 0$ and $x_i \to \infty$ onto unbounded rays $|u_i| \to \infty$ in the recession cone $\mathrm{rec}(P)$. The resulting graph calculus yields both (a)~\emph{multi-invariant scaling rigidity} when quotient and kernel invariants are held $\Theta(1)$, and (b)~\emph{compact Operating Windows and Farkas phase-transition certificates} derived purely from \emph{one-sided} physical walls.

\begin{definition}[Log-Polarity Graph and Balance Couplings]
\label{def:log-polarity-graph}
Let $x = (x_1, \dots, x_n) \in (0, \infty)^n$ have log-coordinates $u_i := \log x_i \in \mathbb{R}$ on vertex set $\mathcal{V} = \{1, \dots, n\}$.
\begin{enumerate}[label=\textup{(\arabic*)},leftmargin=2em,itemsep=2pt]
  \item \emph{Directed polarity edge:} Double each node into signed polarities $(i, \sigma) \in \mathcal{V} \times \{+1(\uparrow), -1(\downarrow)\}$ with $s_{i,\sigma} := \sigma u_i$ (abbreviated $s_i$ along a fixed path). A directed edge $(i, \sigma_i) \to (j, \sigma_j)$ of gain $g_e > 0$ and offset $\beta_e \in \mathbb{R}$ encodes $g_e s_{i,\sigma_i} - \beta_e \le s_{j,\sigma_j}$.
  \item \emph{Path gain and cycle slack:} Along a directed path or cycle $\gamma$ of $k$ edges $(g_s, \beta_s)_{s=0}^{k-1}$, $G_\gamma := \prod_{s=0}^{k-1} g_s > 0$ is its cumulative gain and $\beta_\gamma := \sum_{s=0}^{k-1} \beta_s \prod_{t=s+1}^{k-1} g_t \in \mathbb{R}$ its telescoped slack. Same-polarity cycles yield $s \ge G_\gamma s - \beta_\gamma$, while sign-flip cycles yield $-s \ge G_\gamma s - \beta_\gamma$.
  \item \emph{Balance couplings and cycle determinant:} A \emph{two-sided balance coupling} with exponents $a_e, b_e \in \mathbb{R}$ and log-budget $B_e \ge 0$ is $|a_e u_i + b_e u_j| \le B_e$, encoding $e^{-B_e} \le x_i^{a_e} x_j^{b_e} \le e^{B_e}$. Two couplings $|a_1 u + b_1 v| \le B_1$ and $|a_2 u + b_2 v| \le B_2$ have \emph{scaling-cycle determinant} $\Delta_\gamma := a_1 b_2 - a_2 b_1$.
\end{enumerate}
\end{definition}

\begin{theorem}[Multi-Invariant Scaling Rigidity and Polarity Cycles]
\label{thm:5-1-contagion}
Under Definition~\ref{def:log-polarity-graph}:
\leavevmode
\begin{enumerate}[label=\textup{(\arabic*)},leftmargin=2em,itemsep=2pt]
  \item \emph{Polarity propagation and balance chaining:} Chaining $k$ polarity edges yields $G_\gamma s_0 - C \le s_k$ ($G_\gamma > 0$), violating any cap $s_k \le U$ once $s_0 > (U + C)/G_\gamma$. Chaining $k$ balance couplings with $a_s, b_s \neq 0$ forces $|u_k| \ge A|u_0| - C$ ($A := \prod_s |a_s / b_s| > 0$), so simultaneously holding all chained invariants within finite log-budgets forbids sending $|u_0| \to \infty$ while keeping $|u_k|$ bounded.
  \item \emph{Three-species cycle obstruction:} A unit-gain cycle ($G_\gamma = 1$) with $\beta_\gamma < 0$ has no solution. An amplifying cycle ($G_\gamma > 1$) pins $s \le \beta_\gamma / (G_\gamma - 1)$, a sign-flip cycle pins $s \le \beta_\gamma / (1 + G_\gamma)$, and two balance couplings with $\Delta_\gamma \neq 0$ pin $|u| \le (|b_2|B_1 + |b_1|B_2) / |\Delta_\gamma|$.
  \item \emph{Dimensionless cut:} For $B, K \ge 0$ in $|a u_{\mathrm{inf}} + b u_{\mathrm{core}}| \le B$, unbounded $|u_{\mathrm{inf}}| \to \infty$ coexists with \emph{some} $|u_{\mathrm{core}}| \le K$ if and only if $a = 0$. It coexists with \emph{all} $|u_{\mathrm{core}}| \le K$ if and only if $a = 0$ and $|b|K \le B$.
\end{enumerate}
\end{theorem}

\begin{corollary}[One-Bit Dyadic Witness]
\label{cor:dyadic-witness}
Whenever a feasible scale interval $(\mathrm{lo}, \mathrm{hi})$ exceeds one bit ($0 < 2\,\mathrm{lo} < \mathrm{hi}$), it contains an exact power of two $2^p \in (\mathrm{lo}, \mathrm{hi})$ for some $p \in \mathbb{Z}$.
\end{corollary}

\begin{remark}[Operating Polytope, Recession Cone, and Farkas Duality]
\label{rem:matrix-kernel-cut-cone}
In general $n$ log-tropical coordinates $u_i = \log x_i$, let $A \in \mathbb{R}^{m \times n}$ encode $m$ two-sided balance couplings $|A u| \le B$ (componentwise, $B \in \mathbb{R}_{\ge 0}^m$) and let $C \in \mathbb{R}^{p \times n}$ encode $p$ one-sided caps $C u \le D$ ($D \in \mathbb{R}^p$), cutting out the \emph{operating polytope} $P := \{u \in \mathbb{R}^n : M u \le b\}$ with $M := (A^\top, -A^\top, C^\top)^\top$ and $b := (B^\top, B^\top, D^\top)^\top$. From any feasible point $u_0 \in P$, an unbounded ray $u(t) = u_0 + t d$ ($t \ge 0$, $d \neq 0$) remains inside $P$ for all $t \ge 0$ \emph{if and only if} $d$ lies in the \emph{recession cone}
\[
  \mathrm{rec}(P) \;:=\; \ker A \;\cap\; \{v \in \mathbb{R}^n : C v \le 0\},
\]
generalizing Theorem~\ref{thm:5-1-contagion}\textup{(3)}. By Farkas duality, for nonempty $P$, $\mathrm{rec}(P) = \{0\}$ (compactness of $P$) holds if and only if each signed coordinate vector $\pm e_i$ lies in the dual conic hull $M^\top \mathbb{R}_{\ge 0}^{2m+p}$, whereas $P = \emptyset$ holds if and only if some $y \ge 0$ satisfies $M^\top y = 0$ and $b^\top y < 0$. Classical asymptotic limits (gradient flow, NTK, mean-field, and Neural-ODE) are \emph{tropical boundary degenerations} obtained by deleting a wall of $P$ so that a nonzero ray opens in $\mathrm{rec}(P)$. Likewise, in Part~IV, Theorem~\ref{thm:part5-operating-window-triangle} below represents a \emph{single-learning-rate} phenomenological slice $(\eta, T)$: splitting timescales $(\eta_{\mathrm{out}}^{\mathrm{ep}}, \tilde{\eta}_{\mathrm{hid}}^{\mathrm{ep}})$ in Theorem~\ref{thm:ch10-autonomous-m2-cesgd} enlarges $\ker A$ to open an explicit recession-cone degree of freedom for bounded activations, whereas positively $1$-homogeneous $\JMk{3}$ cones in Main Theorem~I\textup{(1)} (Theorem~\ref{thm:ch15-unfrozen-euler-ratchet}) close directly along the $1:1$ equal-rate slice.
\end{remark}

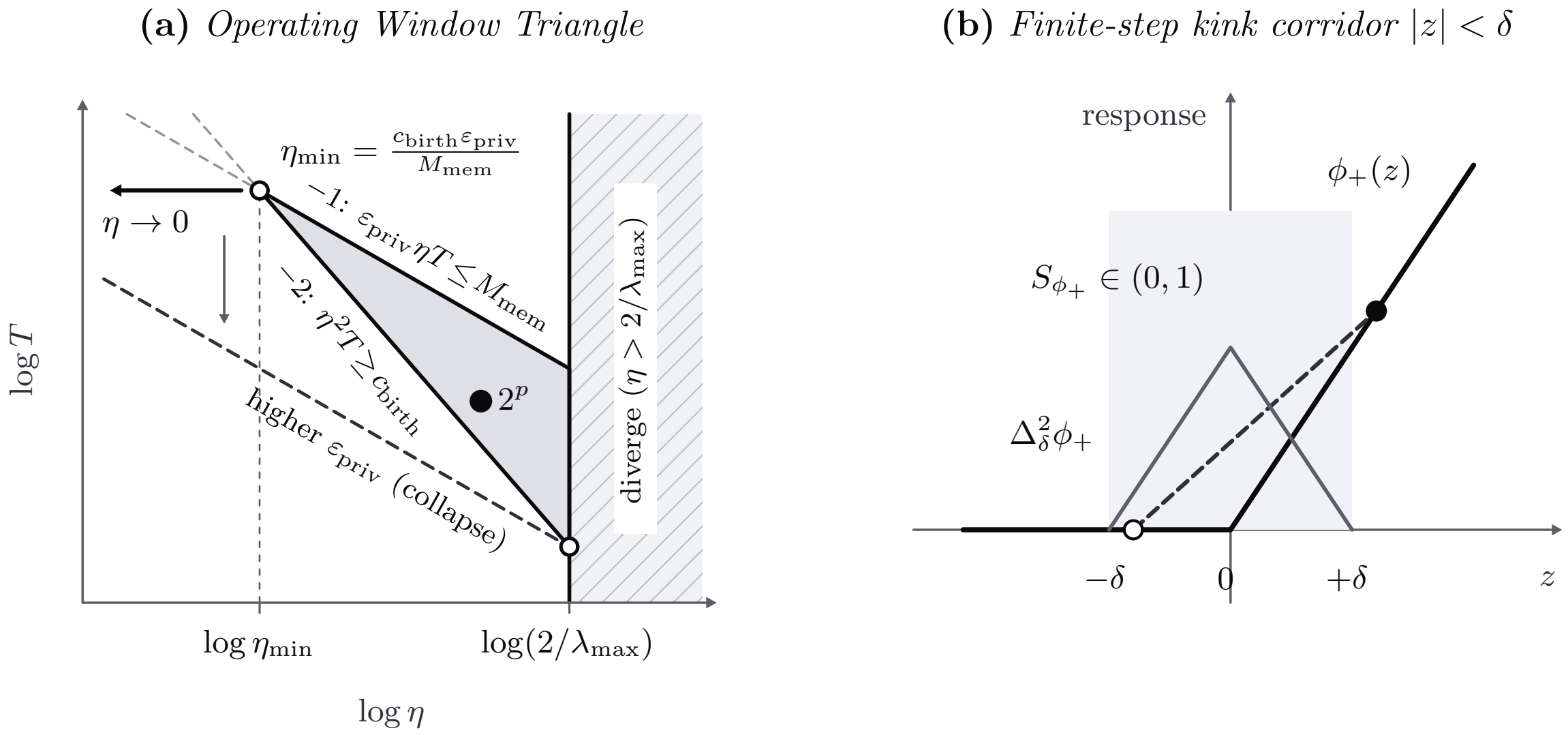
\begin{figure}[ht]
\centering
\resizebox{\textwidth}{!}{\input{figures/fig7_infogeo_and_contagion.tex}}
\caption{Operating Window Triangle and kink-crossing Carry (Chapter~\ref{sec:finite-operating-windows}): \textbf{(a)}~in $(\log\eta, \log T)$ coordinates, the three one-sided physical walls of Theorem~\ref{thm:part5-operating-window-triangle}---the vertical Nyquist ceiling $\eta \le 2/\lambda_{\max}$, the slope-$-1$ private-noise memorization roof $\varepsilon_{\mathrm{priv}}\eta T \le M_{\mathrm{mem}}$, and the steeper slope-$-2$ second-order feature-birth floor $\eta^2 T \ge c_{\mathrm{birth}}$---enclose a compact interior Operating Window Triangle anchored at the left apex $\eta_{\min} = c_{\mathrm{birth}}\varepsilon_{\mathrm{priv}}/M_{\mathrm{mem}} > 0$ (ejecting $\eta \to 0$ across the floor), containing an exact dyadic $2^p$ step-size witness whenever $\varepsilon_{\mathrm{priv}} < M_{\mathrm{mem}}/(\lambda_{\max}c_{\mathrm{birth}})$ (Corollary~\ref{cor:dyadic-witness}), and collapsing to the empty set past the phase-transition threshold $\varepsilon_{\mathrm{priv}} > 2M_{\mathrm{mem}}/(\lambda_{\max}c_{\mathrm{birth}})$; \textbf{(b)}~at finite scale $\delta > 0$, straddling $z = 0$ on the unit-kink ramp $\phi_+(z) = \max(z, 0)$ opens fractional secants $S_{\phi_+} \in (0, 1)$ and the compact hat kernel $\Delta^2_\delta\phi_+(z) = \max(\delta - |z|, 0)$ (Proposition~\ref{thm:5-4-kink}).}
\label{fig:infogeo-contagion}
\end{figure}

Crucially, proving that viable training stays strictly away from $\eta \to 0$ needs \emph{no} artificial two-sided $\Theta(1)$ assumption on $\eta^2 T$. Combining the three physical \emph{one-sided} walls directly in Theorem~\ref{thm:5-1-contagion}\textup{(2)} closes a same-polarity amplifying cycle of gain $G_\gamma = 2 > 1$ that pins $(\eta, T)$ inside a compact triangle and exposes an exact noise-driven phase transition (Figure~\ref{fig:infogeo-contagion}\textup{(a)}).

Fix positive constants $c_{\mathrm{birth}}, \varepsilon_{\mathrm{priv}}, M_{\mathrm{mem}}, \lambda_{\max} > 0$, write $s_1 := \log(1/\eta)$ and $s_2 := \log T$ for $\eta, T > 0$, and impose only the three one-sided physical walls: \textup{(i)}~second-order feature-birth / saddle-escape floor $\eta^2 T \ge c_{\mathrm{birth}}$ (edge $s_1 \to s_2$, $g_1 = 2$, $\beta_1 = -\log c_{\mathrm{birth}}$); \textup{(ii)}~first-order private-noise memorization ceiling $\varepsilon_{\mathrm{priv}}\,\eta T \le M_{\mathrm{mem}}$ (edge $s_2 \to s_1$, $g_2 = 1$, $\beta_2 = \log(M_{\mathrm{mem}}/\varepsilon_{\mathrm{priv}})$); and \textup{(iii)}~Nyquist stability wall $\eta \le 2/\lambda_{\max}$ ($s_1 \ge \log(\lambda_{\max}/2)$). Edges~\textup{(i)--(ii)} form a same-polarity amplifying cycle of gain $G_\gamma = g_1 g_2 = 2 > 1$ and slack $\beta_\gamma = \log\bigl(M_{\mathrm{mem}}/(c_{\mathrm{birth}}\varepsilon_{\mathrm{priv}})\bigr)$. Define
\[
  \eta_{\min} \;:=\; \frac{c_{\mathrm{birth}}\,\varepsilon_{\mathrm{priv}}}{M_{\mathrm{mem}}} \;>\; 0,
  \qquad
  T_{\min} \;:=\; \frac{\lambda_{\max}^2 c_{\mathrm{birth}}}{4},
  \qquad
  T_{\max} \;:=\; \frac{M_{\mathrm{mem}}^2}{\varepsilon_{\mathrm{priv}}^2 c_{\mathrm{birth}}}.
\]

\begin{theorem}[Single-Learning-Rate Operating Window Triangle and Phase-Transition Collapse]
\label{thm:part5-operating-window-triangle}
Under the three one-sided walls \textup{(i)--(iii)} and constants $\eta_{\min}, T_{\min}, T_{\max}$ defined above:
\leavevmode
\begin{enumerate}[label=\textup{(\arabic*)},leftmargin=2em,itemsep=2pt]
  \item \emph{Compact Operating Window Triangle:} Every feasible pair $(\eta, T)$ satisfies $\eta \in [\eta_{\min}, 2/\lambda_{\max}]$ and $T \in [T_{\min}, T_{\max}]$.
  \item \emph{Noise-driven phase-transition collapse:} Whenever $\varepsilon_{\mathrm{priv}} > \frac{2 M_{\mathrm{mem}}}{\lambda_{\max} c_{\mathrm{birth}}}$, one has $\eta_{\min} > 2/\lambda_{\max}$ and the feasible set of \textup{(i)--(iii)} is strictly empty.
  \item \emph{One-bit dyadic step-size witness:} Whenever $\varepsilon_{\mathrm{priv}} < \frac{M_{\mathrm{mem}}}{\lambda_{\max} c_{\mathrm{birth}}}$, Corollary~\ref{cor:dyadic-witness} yields $p \in \mathbb{Z}$ with $\eta = 2^p \in (\eta_{\min}, 2/\lambda_{\max})$ and non-degenerate feasible horizon $T \in \bigl[c_{\mathrm{birth}}/\eta^2,\; M_{\mathrm{mem}}/(\varepsilon_{\mathrm{priv}}\eta)\bigr]$.
\end{enumerate}
\end{theorem}

Here the four wall constants $(c_{\mathrm{birth}}, \varepsilon_{\mathrm{priv}}, M_{\mathrm{mem}}, \lambda_{\max})$ summarize a \emph{single-learning-rate} phenomenological slice of Part~IV's finite-scale dynamics: $c_{\mathrm{birth}}$ corresponds to second-order ignition (Chapter~\ref{sec:hinge-optimize} and Theorem~\ref{thm:ch10-autonomous-m2-cesgd}), $\varepsilon_{\mathrm{priv}}/M_{\mathrm{mem}}$ to first-order variance drift relative to the active margin budget (Chapters~\ref{sec:antilazy-ratchet-metric} and~\ref{sec:ratchet-enclosure-chapter}), and $2/\lambda_{\max}$ to the finite-step stability ceiling. In Farkas form with $M = \bigl(\begin{smallmatrix}-2&-1\\1&1\\1&0\end{smallmatrix}\bigr)$ and $b = \bigl(-\log c_{\mathrm{birth}},\, \log(M_{\mathrm{mem}}/\varepsilon_{\mathrm{priv}}),\, \log(2/\lambda_{\max})\bigr)^\top$, the non-negative combinations $(1,1,0)$, $(0,0,1)$, $(1,0,2)$, and $(1,2,0)$ generate $-e_1, +e_1, -e_2, +e_2$ explicitly (certifying $\mathrm{rec}(P) = \{0\}$), while the null certificate $y = (1,1,1)^\top$ gives $M^\top y = 0$ and $b^\top y = \log\bigl(2 M_{\mathrm{mem}}/(\lambda_{\max} c_{\mathrm{birth}}\varepsilon_{\mathrm{priv}})\bigr)$, turning strictly negative precisely at the collapse threshold of~(2).

In $(\log\eta, \log T)$ coordinates, \textup{(i)--(iii)} cut out the compact triangle bounded below by the slope-$-2$ floor $\log T \ge \log c_{\mathrm{birth}} - 2\log\eta$, above by the slope-$-1$ roof $\log T \le \log(M_{\mathrm{mem}}/\varepsilon_{\mathrm{priv}}) - \log\eta$, and on the right by the vertical Nyquist wall $\log\eta \le \log(2/\lambda_{\max})$, anchored at the left apex $(\log\eta_{\min}, \log T_{\max})$ that ejects $\eta \to 0$ across the steeper floor. Intuitively, sending $\eta \to 0$ with $T \asymp \eta^{-2}$ to sustain feature birth drives the first-order noise clock $\varepsilon_{\mathrm{priv}}\eta T \asymp \varepsilon_{\mathrm{priv}}/\eta \to +\infty$ past $M_{\mathrm{mem}}$ first; pacing $T \asymp \eta^{-1}$ slows the birth clock $\eta^2 T \asymp \eta \to 0$ and freezes training on the saddle. In~(2), no $(\eta, T) \in (0, \infty)^2$ escapes symmetric saddles before private-noise memorization or Nyquist divergence, while~(3) sits at least one bit below that threshold. The lower floor $\eta \ge \eta_{\min} > 0$ specifically governs the second-order feature-birth and saddle-escape window; once features have opened, post-birth margin refinement on bounded activations scales down the step ceiling as $O((1 + \Lambda_{\mathrm{goal}})^{-2})$ at tighter target accuracy $\varepsilon_{\mathrm{goal}}$ (Main Theorem~I\textup{(3)}, Theorem~\ref{thm:ch15-unfrozen-euler-ratchet}). The same polarity calculus separates width ($m$) and depth ($L$) scaling regimes without misstating what $1/m$ mean-field or $1/L$ residual limits actually alter.

\begin{example}[Worked Rational Operating Polytope and Wall-Deleted Recession Rays]
\label{ex:part5-tropical-rays-and-slices}
Instantiate Theorem~\ref{thm:part5-operating-window-triangle} and Remark~\ref{rem:matrix-kernel-cut-cone} at $\lambda_{\max} = 1$, $c_{\mathrm{birth}} = 1$, $M_{\mathrm{mem}} = 8$, and drift rate $\varepsilon_{\mathrm{priv}} = \frac{1}{2}$ (strictly below the Farkas emptiness threshold $\frac{2M_{\mathrm{mem}}}{\lambda_{\max}c_{\mathrm{birth}}} = 16$ and the one-bit dyadic threshold $8$). The three one-sided half-spaces enclose a bounded polyhedron projecting onto
\[
  \eta \;\in\; \Bigl[\eta_{\min},\, \frac{2}{\lambda_{\max}}\Bigr] \;=\; \Bigl[\frac{1}{16},\, 2\Bigr],
  \qquad
  T \;\in\; [T_{\min},\, T_{\max}] \;=\; \Bigl[\frac{1}{4},\, 256\Bigr],
\]
containing the dyadic interior point $\eta = 2^{-1} = \frac{1}{2} \in (\frac{1}{16}, 2)$ with feasible horizon $T \in [4, 32]$: at $T = 16$, the quadratic lower wall holds with slack ($\eta^2 T = 4 \ge 1 = c_{\mathrm{birth}}$) while the linear upper wall remains halved ($\varepsilon_{\mathrm{priv}}\eta T = 4 \le 8 = M_{\mathrm{mem}}$). Raising $\varepsilon_{\mathrm{priv}}$ past $16$ to $\varepsilon_{\mathrm{priv}} = 32$ flips $\eta_{\min} = 4 > 2 = 2/\lambda_{\max}$, collapsing the polyhedron to $P = \emptyset$ with dual Farkas certificate $b^\top(1, 1, 1)^\top = -\log 2 < 0$.

In log-coordinates $(u_1, u_2) = (\log\eta, \log T) \in \mathbb{R}^2$, deleting either inclined facet breaks $\mathrm{rec}(P) = \{0\}$ and opens an explicit unbounded ray $u(t) = u_0 + t d$ ($t \ge 0$):
\begin{itemize}[leftmargin=1.8em,itemsep=2pt,topsep=2pt]
  \item \emph{Deleting the linear upper wall~\textup{(ii)}:} The ray $d = (-1, 2)$ ($\eta = \eta_0 e^{-t} \to 0$, $T = T_0 e^{2t} \to \infty$) enters $\mathrm{rec}(P)$, holding the quadratic invariant $\eta^2 T$ fixed while driving the linear clock $\varepsilon_{\mathrm{priv}}\eta T \propto e^t \to +\infty$.
  \item \emph{Deleting the quadratic lower wall~\textup{(i)}:} The continuum-flow ray $d = (-1, 1)$ ($\eta = \eta_0 e^{-t} \to 0$, $T = T_0 e^t \to \infty$) enters $\mathrm{rec}(P)$, holding linear horizon $\eta T$ bounded while driving quadratic Carry $\eta^2 T \propto e^{-t} \to 0$.
\end{itemize}
In Book~I (Chapter~\ref{sec:antilazy-ratchet-metric}), positively $1$-homogeneous $2$-layer $\JMk{3}$ cones (Main Theorem~I\textup{(1)}) operate directly inside this $2$-variable single-rate triangle ($\eta_1 = \eta_2 = \eta \in [\eta_{\min}, 2/\lambda_{\max}]$), whereas lifting to $3$ log-variables $(\log\eta_{\mathrm{out}}^{\mathrm{ep}}, \log\tilde{\eta}_{\mathrm{hid}}^{\mathrm{ep}}, \log T) \in \mathbb{R}^3$ enlarges $\ker A$ by one dimension to accommodate the $(1 + \Lambda_{\mathrm{goal}})^{-2}$ bounded-activation refinement scaling of Main Theorem~I\textup{(3)} and Theorem~\ref{thm:ch10-autonomous-m2-cesgd}.
\end{example}

Fix constants $C_{\mathrm{var}}, c_{\mathrm{feat}} > 0$ and per-unit readout scale $s > 0$ to contrast $1/\sqrt{m}$ output normalization against $1/m$ mean-field scaling \cite{arXiv:1804.06561,arXiv:1805.00915,arXiv:2011.14522}, and contrast unskipped plain stacks, $1/L$ Neural-ODE residuals $h_\ell = h_{\ell-1} + \frac{1}{L}\sigma(A_\ell h_{\ell-1} + b_\ell)$, and unattenuated unit-skip ($\alpha_{\mathrm{skip}} = \beta_{\mathrm{skip}} = 1$) residual stacks.

\begin{corollary}[Width and Depth Scaling Separation]
\label{cor:part5-width-depth-separation}
Under the scaling regimes introduced above:
\leavevmode
\begin{enumerate}[label=\textup{(\arabic*)},leftmargin=2em,itemsep=2pt]
  \item \emph{Width separation ($1/\sqrt{m}$ versus $1/m$ mean-field):}
  \begin{itemize}[leftmargin=1.5em,itemsep=1pt,topsep=2pt]
    \item \emph{$1/\sqrt{m}$ NTK cap:} Chaining $m(\Delta w)^2 \le C_{\mathrm{var}}$ with $\Delta w \ge c_{\mathrm{feat}}$ (Theorem~\ref{thm:5-1-contagion}\textup{(1)}) pins $m \le C_{\mathrm{var}}/c_{\mathrm{feat}}^2$.
    \item \emph{$1/m$ mean-field cut:} Zeroing the coupling exponent $a_e = 0$ (Theorem~\ref{thm:5-1-contagion}\textup{(3)}) preserves $\Delta w = \Theta(1)$ as $m \to \infty$, whereas sending fiber multiplicity $k \to \infty$ dissolves the discrete $k$-unit share floor $\tau_k(w) \ge 1/k$ (Definition~\ref{def:redundancy-tension}\textup{(2)}, Theorem~\ref{thm:3-5-redundant}).
    \item \emph{Pullback exponent mismatch:} Holding both $m s = \Theta(1)$ and $m s^2 = \Theta(1)$ (Theorem~\ref{thm:hinge-fa-bn}) yields a $\Delta_\gamma = 1 \neq 0$ cycle, so $s = \Theta(m^{-1})$ forces $m s^2 = \Theta(m^{-1}) \to 0$.
  \end{itemize}
  \item \emph{Depth separation (plain stack versus $1/L$ Neural-ODE versus unit skip):}
  \begin{itemize}[leftmargin=1.5em,itemsep=1pt,topsep=2pt]
    \item \emph{Plain stack:} Unskipped distortion hits $L \le L_{\max}(\rho_{\mathrm{dist}}(0), \rho_{\mathrm{crit}}, \alpha_{\min})$ (Theorem~\ref{thm:hinge-depth-ceiling}\textup{(1)}).
    \item \emph{$1/L$ Neural-ODE:} Pre-activations $z_\ell = A_\ell h_{\ell-1} + b_\ell$ stay $\Theta(1)$, while $F_\ell = I + O(1/L)$ contracts toward the identity ($\rho \to 1$).
    \item \emph{Unit skip:} Relative transverse-to-coherent distortion contracts geometrically as $(c_{\mathrm{trans}}/\lambda_{\mathrm{coh}})^{2(L-1)}$ under $c_{\mathrm{trans}} < \lambda_{\mathrm{coh}}$ at $\eta_{\mathrm{c}} = b_1 = 0$ (Proposition~\ref{prop:ch16-wall2-eintra}; cf.\ Theorem~\ref{thm:hinge-depth-ceiling}).
  \end{itemize}
\end{enumerate}
\end{corollary}

In~(1), $1/m$ mean-field scaling retains initial support diversity in $\rho_0$ yet replaces discrete redundant fibers by a continuous density, while $m s^2 \to 0$ extinguishes $t = 0$ random pullback ignition as $m \to \infty$. In~(2), because $1/L$ multiplies \emph{outside} $\sigma$, it never collapses kink widths $h, \delta \to 0$---instead erasing inter-layer composition Carry and space--time Ratchet Flow homogeneity (Part~III). By contrast, in Proposition~\ref{prop:ch16-wall2-eintra}'s $2 \times 2$ spatial filter $\bigl(\begin{smallmatrix} a_{\parallel} & \eta_{\mathrm{c}} \\ b & c_{\mathrm{trans}} \end{smallmatrix}\bigr)$ (where $\lambda_{\mathrm{coh}}$ is the coherent signal gain, $c_{\mathrm{trans}}$ the transverse gain, $a_{\parallel}$ the parallel dispersion gain, $\eta_{\mathrm{c}}, b_1$ the off-diagonal cross-leakages, and $\lambda_+^{\mathrm{Per}}$ the Perron root), unit skips avoid $1/L$ branch attenuation altogether, contracting transverse distortion at rate $(c_{\mathrm{trans}}/\lambda_{\mathrm{coh}})^{2(L-1)}$ when cross-leakage vanishes ($\eta_{\mathrm{c}} = b_1 = 0$). On uniform plain stacks, submultiplicativity forces $\lambda_{\mathrm{coh}} \le a_{\parallel} \le \lambda_+^{\mathrm{Per}}$, so $(\lambda_+^{\mathrm{Per}}/\lambda_{\mathrm{coh}})^{2(L-1)} \ge 1$ never contracts on its own: across finite depth $2 \le L \le L_{\max}$, the off-diagonal cross-leakage term multiplying $\delta_\perp^2$ is suppressed by $\eta_{\mathrm{c}}^2$ (and drops out identically at $\eta_{\mathrm{c}} = b_1 = 0$), whereas residual/skip branches ($\alpha_{\mathrm{skip},\ell} > 0$) admit $\lambda_+^{\mathrm{Per}} < \lambda_{\mathrm{ub}} < \lambda_{\mathrm{coh}}$ and contract geometrically as $(\lambda_{\mathrm{ub}}/\lambda_{\mathrm{coh}})^{2(L-1)}$.

%% file: figures/fig7_infogeo_and_contagion.tex
\begingroup
\linespread{1.0}\selectfont\normalfont\normalsize
\setlength{\unitlength}{1pt}%
\setlength{\parindent}{0pt}%
\definecolor{ink}{rgb}{0.04,0.04,0.05}%
\definecolor{slate}{rgb}{0.18,0.19,0.22}%
\definecolor{muted}{rgb}{0.24,0.25,0.28}%
\providecommand{\partsc}[1]{}\renewcommand{\partsc}[1]{{\small\color{slate}P{\scriptsize\kern0.05em A\kern0.05em R\kern0.05em T}~#1}}%
\providecommand{\partch}[1]{}\renewcommand{\partch}[1]{{\scalebox{0.90}{\small\itshape\color{slate} #1}}}%
\providecommand{\partnm}[1]{}\renewcommand{\partnm}[1]{{\small\bfseries\color{ink} #1}}%
\providecommand{\ptitle}[2]{}\renewcommand{\ptitle}[2]{{\small\textbf{(#1)}\ \textit{#2}}}%
\providecommand{\flbl}[1]{}\renewcommand{\flbl}[1]{{\small #1}}%
\providecommand{\fbf}[1]{}\renewcommand{\fbf}[1]{{\small\bfseries #1}}%
\providecommand{\fit}[1]{}\renewcommand{\fit}[1]{{\scalebox{0.90}{\small\itshape\color{slate} #1}}}%
\providecommand{\axlbl}[1]{}\renewcommand{\axlbl}[1]{{\footnotesize\color{slate} #1}}%
\providecommand{\fsm}[1]{}\renewcommand{\fsm}[1]{{\footnotesize #1}}%
\providecommand{\fsmbf}[1]{}\renewcommand{\fsmbf}[1]{{\footnotesize\bfseries #1}}%
\vbox to 218.00bp{\hbox to 456.00bp{\color{ink}%
  \begin{picture}(456.00,218.00)(0,0)%
    \put(0,0){\includegraphics[width=456.00bp,height=218.00bp]{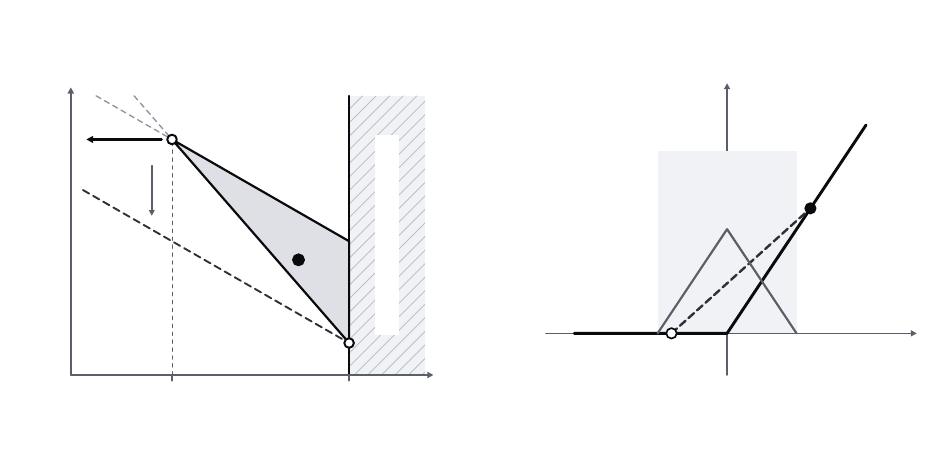}}%
    \put(13.00,194.00){\parbox{212.00bp}{\centering \ptitle{a}{Operating Window Triangle}}}
    \put(88.57,159.06){\parbox{82.00bp}{\raggedright \fsm{$\eta_{\min} = \tfrac{c_{\mathrm{birth}}\varepsilon_{\mathrm{priv}}}{M_{\mathrm{mem}}}$}}}
    \put(39.50,139.56){\parbox{42.00bp}{\raggedright \fsm{$\eta \to 0$}}}
    \put(129.16,133.74){\makebox(0,0){\rotatebox{-29.89}{{\scriptsize $-1$: $\varepsilon_{\mathrm{priv}}\eta T \!\le\! M_{\mathrm{mem}}$}}}}
    \put(108.68,108.55){\makebox(0,0){\rotatebox{-48.98}{{\scriptsize $-2$: $\eta^2 T \!\ge\! c_{\mathrm{birth}}$}}}}
    \put(114.94,74.14){\makebox(0,0){\rotatebox{-29.89}{{\scriptsize higher $\varepsilon_{\mathrm{priv}}$ (collapse)}}}}
    \put(185.79,105.00){\makebox(0,0){\rotatebox{90.00}{{\scriptsize diverge ($\eta > 2/\lambda_{\max}$)}}}}
    \put(148.49,91.78){\parbox{22.00bp}{\raggedright \fsmbf{$2^p$}}}
    \put(60.57,24.00){\parbox{44.00bp}{\centering \fsm{$\log\eta_{\min}$}}}
    \put(136.57,24.00){\parbox{62.00bp}{\centering \fsm{$\log(2/\lambda_{\max})$}}}
    \put(64.00,5.00){\parbox{110.00bp}{\centering \axlbl{$\log\eta$}}}
    \put(14.00,65.00){\rotatebox{90}{\parbox{80.00bp}{\centering \axlbl{$\log T$}}}}
    \put(244.00,194.00){\parbox{210.00bp}{\centering \ptitle{b}{Finite-step kink corridor $|z| < \delta$}}}
    \put(291.50,168.00){\parbox{52.00bp}{\raggedleft \axlbl{response}}}
    \put(422.00,42.00){\parbox{18.00bp}{\raggedleft \axlbl{$z$}}}
    \put(377.00,154.00){\parbox{74.00bp}{\raggedright \fsmbf{$\phi_+(z)$}}}
    \put(251.00,124.00){\parbox{92.00bp}{\raggedleft \fsm{$S_{\phi_+} \in (0, 1)$}}}
    \put(244.65,82.00){\parbox{68.00bp}{\raggedleft \fsm{$\Delta^2_\delta\phi_+$}}}
    \put(301.65,42.00){\parbox{28.00bp}{\centering \fsm{$-\delta$}}}
    \put(341.00,42.00){\parbox{16.00bp}{\centering \fsm{$0$}}}
    \put(368.35,42.00){\parbox{28.00bp}{\centering \fsm{$+\delta$}}}%
  \end{picture}\hss}\vss}%
\endgroup

%% file: chapters/ch18c_scale_native_positioning/index.tex
\section{Scale-Native Analysis}
\label{sec:part5-scale-native-positioning}

Chapters~\ref{sec:contagion-infinity} and~\ref{sec:finite-operating-windows} constructed the first two universal structures of \emph{Scale-Native Analysis}: step-$2$ Carry cochains with Chen--Holonomy duality over commutative rings, and finite operating polytopes with Farkas recession cones and single-cutoff windows. This closing chapter of Book~II establishes the remaining two structures directly over an arbitrary linear ordered field $(\mathbb{F}, +, \cdot, \le)$---split-Borel--Schur algebra and $(1 - s^2)$ causal cone compression semigroups---completing a four-pillar algebraic toolkit using $\{+, -, \times, \div, \le\}$ alone. Sections~\ref{sec:contagion-zoo}--\ref{sec:contagion-gronwall-loo} then record Book~I (Parts~I--IV) as the worked neural realization of all four pillars, classify every continuum-projection degeneration (Tables~\ref{tab:limit-purge-comparison}--\ref{tab:emergent-zoo}), position the theory against four neighboring mathematical traditions, and exhibit the resulting three-tier algebraic stratification (Table~\ref{tab:algebraic-closure-tiers}).

\subsection{Split-Borel--Schur Algebra and Causal Cone Compression}
\label{sec:borel-schur-semigroups}

Let $(\mathbb{F}, +, \cdot, \le)$ be any linear ordered field (for instance $\mathbb{Q}$, any real-closed field, or $\mathbb{R}$). Over a general ordered field, Cauchy limits, Dedekind completeness, radicals, eigenvalues, and transcendental functions do not exist; nevertheless, both the static triangular invariance theory and the dynamical irreversible cone theory of Book~I close as exact, self-contained theorems over $\mathbb{F}$.

\paragraph{Split-Borel unipotent annihilation and rational $LDL^\top$ SOS certificates.}
On the symmetric positive cone $\Sym_r^+(\mathbb{F}) := \{G \in \Sym_r(\mathbb{F}) : G \succ 0\}$ over an arbitrary linear ordered field $\mathbb{F}$, the split solvable lower-triangular Borel group $B(r, \mathbb{F}) = T(r, \mathbb{F}) \ltimes U(r, \mathbb{F})$ \cite{borel1991linear}---semidirect product of the invertible diagonal scale torus $T(r, \mathbb{F})$ and the unit lower-triangular unipotent radical $U(r, \mathbb{F})$ ($L_{ii} = 1$)---acts by congruence $G \mapsto L G L^\top$. Because $U(r, \mathbb{F})$ acts freely on the triangular shear coordinates, every $G \in \Sym_r^+(\mathbb{F})$ admits a unique radical-free Gauss--Jacobi factorization $G = L_0 D L_0^\top$ with $L_0 \in U(r, \mathbb{F})$ and positive diagonal $D = \mathrm{diag}(S_1(G), \dots, S_r(G))$ closing in $\{+, -, \times, \div\}$ over $\mathbb{F}$ (with $B(r, \mathbb{F})$-orbits indexed by the square classes $(S_k(G))_{k=1}^r \in (\mathbb{F}_{>0}/(\mathbb{F}^\times)^2)^r$, and the positive-diagonal subgroup $B^+(r, \mathbb{F})$ acting simply transitively whenever $\mathbb{F}_{>0} = (\mathbb{F}^\times)^2$, e.g.\ over real-closed fields or $\mathbb{R}$). Viewed through the classical theory of homogeneous convex cones and prehomogeneous vector spaces $(B(r), \Sym_r)$ \cite{vinberg1963homogeneous,gindikin1964analysis,satokimura1977classification} (and modified Cholesky innovation decompositions in multivariate statistics \cite{pourahmadi1999joint}), hierarchical coarse-to-fine shear interference is precisely the action of the unipotent radical $U(r, \mathbb{F})$, the leading principal minors $\Delta_0(G) := 1$, $\Delta_k(G) := \det G_{\le k}$ ($1 \le k \le r$) are the fundamental relative invariants of $B(r, \mathbb{F})$, and their ratios $S_k(G) := \Delta_k(G)/\Delta_{k-1}(G) > 0$ annihilate $U(r, \mathbb{F})$ identically (whereas orthogonal $O(r)$ eigendecomposition fails to exist over general ordered fields $\mathbb{F}$---leaving $\mathbb{Q}$ already at $r = 2$ and failing in radicals for $r \ge 5$---and $O(r)$-traces inflate quadratically under $U(r, \mathbb{F})$). For $G \in \Sym_r(\mathbb{F})$, write $G \succ 0$ if $u^\top G u > 0$ for all $u \in \mathbb{F}^r \setminus \{0\}$ (and $G \succeq 0$ if $u^\top G u \ge 0$ for all $u \in \mathbb{F}^r$).

\begin{theorem}[Ordered-Field Split-Borel Invariance, Rational SOS, and Polynomial Matrix AM--GM]
\label{thm:part5-borel-schur-sos}
Over any linear ordered field $(\mathbb{F}, +, \cdot, \le)$ and every integer $r \ge 1$:
\leavevmode
\begin{enumerate}[label=\textup{(\arabic*)},leftmargin=2em,itemsep=2pt]
  \item \emph{Split-Borel relative invariance (unipotent annihilation):} If $G \in \Sym_r(\mathbb{F})$ satisfies $\Delta_k(G) > 0$ for all $k \in [r]$ and $L \in B(r, \mathbb{F})$, then $G' := L G L^\top$ satisfies $\Delta_k(G') = \bigl(\prod_{i=1}^k L_{ii}^2\bigr)\Delta_k(G) > 0$ and
  \[
    S_k(L G L^\top) \;=\; L_{kk}^2\,S_k(G) \qquad (1 \le k \le r).
  \]
  In particular, the unipotent radical $U(r, \mathbb{F})$ acts trivially on every $S_k(G)$, and $\det G = \prod_{k=1}^r S_k(G)$.
  \item \emph{Rational $LDL^\top$ Positivstellensatz SOS certificate:} $G \succ 0$ if and only if $\Delta_k(G) > 0$ for all $k \in [r]$. In that case, there is a unique $L_0 \in U(r, \mathbb{F})$ (with columns $\ell_{0,1}, \dots, \ell_{0,r} \in \mathbb{F}^r$) such that $G = L_0\,\mathrm{diag}(S_1(G), \dots, S_r(G))\,L_0^\top$, yielding the rational sum-of-squares certificate
  \[
    u^\top G u \;=\; \sum_{k=1}^r S_k(G)\,(\ell_{0,k}^\top u)^2 \qquad (\forall u \in \mathbb{F}^r).
  \]
  \item \emph{Polynomial Matrix AM--GM and Pl\"ucker/Grassmann alignment:} Every pair $A, B \in \Sym_r(\mathbb{F})$ with $A, B \succeq 0$ satisfies $(\tr(AB))^r \ge r^r\,\det A\,\det B$. For any $V, C \in \mathbb{F}^{m \times r}$ with $C^\top C, V^\top V \succ 0$, the Pl\"ucker/Grassmann alignment $\rho_{\mathrm{align}}(V, C) := (\det(V^\top C))^2 / \bigl(\det(V^\top V)\det(C^\top C)\bigr)$ lies in $[0, 1]$ and is invariant under all right actions $(V R_1, C R_2)$ with $R_1, R_2 \in \mathrm{GL}_r(\mathbb{F})$.
\end{enumerate}
\end{theorem}

Theorem~\ref{thm:part5-borel-schur-sos} sharpens the classical logical hierarchy of ordered algebra. Tarski's quantifier-elimination decidability \cite{tarski1951decision} applies to \emph{real-closed fields} (\textbf{Tier~II}), which supply square roots and odd-degree roots. By contrast, \textbf{Tier~I} rational $LDL^\top$ Positivstellensatz sum-of-squares certificates require strictly weaker axioms than real-closed fields, closing over \emph{every} linear ordered field (including $\mathbb{Q}$ itself) via $\{+, -, \times, \div, \le\}$ alone with neither square roots nor odd-degree roots.

\begin{example}[Rational Borel--Schur Annihilation vs.\ Euclidean Trace Collapse over $\mathbb{Q}$]
\label{ex:part5-rational-borel-shear}
Consider a $2$-stage feature Gram matrix over $\mathbb{Q}$ in which an already-opened coarse feature of variance $G_{CC} = 2$ mixes into a newly birthing fine feature of orthogonal variance $S_{F|C} = 1$ with an arbitrary rational Borel shear $M \in \mathbb{Q}$ via $L_0 := \bigl(\begin{smallmatrix} 1 & 0 \\ M & 1 \end{smallmatrix}\bigr) \in U(2, \mathbb{Q})$:
\[
  G(M)
  \;=\; L_0\begin{pmatrix} 2 & 0 \\ 0 & 1 \end{pmatrix}L_0^\top
  \;=\; \begin{pmatrix} 2 & 2M \\ 2M & 1 + 2M^2 \end{pmatrix} \;\in\; \Sym_2^+(\mathbb{Q}).
\]
Orthogonal $O(2)$-invariants fail on two fronts simultaneously: the eigenvalues $\frac{1}{2}\bigl(3 + 2M^2 \pm \sqrt{(1 + 2M^2)^2 + 8M^2}\bigr)$ leave $\mathbb{Q}$ (at $M = 1$, $\frac{5 \pm \sqrt{17}}{2} \notin \mathbb{Q}$), and the rational trace-based minor bound $\det G(M) / \tr G(M) = \frac{2}{3 + 2M^2}$ collapses by six orders of magnitude from $\frac{2}{3}$ at $M = 0$ to $\frac{2}{2{,}000{,}003} < 10^{-6}$ at $M = 10^3$. By contrast, Theorem~\ref{thm:part5-borel-schur-sos}\textup{(1)--(2)} computes $\Delta_1(G(M)) = 2$ and $\Delta_2(G(M)) = 2(1 + 2M^2) - 4M^2 = 2$, so the sequential Schur heights $S_1(G(M)) = 2$ and $S_2(G(M)) = 1$ are \emph{identically independent of $M$}, yielding the radical-free rational sum-of-squares certificate
\[
  u^\top G(M) u \;=\; 2(u_1 + M u_2)^2 + u_2^2 \qquad (\forall u = (u_1, u_2)^\top \in \mathbb{Q}^2).
\]
Pairing $A = G(M)$ with the inverse-sheared dual sensitivity Gram $B(M) = L_0^{-\top}\mathrm{diag}(\frac{1}{2}, 1)L_0^{-1} = \bigl(\begin{smallmatrix} \frac{1}{2} + M^2 & -M \\ -M & 1 \end{smallmatrix}\bigr)$ in Theorem~\ref{thm:part5-borel-schur-sos}\textup{(3)} gives $(\tr(AB))^2 = 2^2 = 4 = 2^2 \det A\,\det B$ for every $M \in \mathbb{Q}$, exhibiting in miniature why Book~I's primal--dual Ratchet mechanism (Chapter~\ref{sec:ratchet-flow-semigroup}) eliminates coarse-to-fine shear at all orders without $\tr G(M)$ ever entering a denominator.
\end{example}

\paragraph{Causal $(1 - s^2)$ cone compression semigroup versus reversible $SO^+(1, 1, \mathbb{F})$.}
Equip $\mathbb{F}^2$ with the indefinite quadratic form $Q(w, a) := w^2 - a^2$, strict forward causal cone $\mathcal{K}_+ := \{(w, a) \in \mathbb{F}^2 : w > |a|\}$, aligned null rays $\{w = \pm a\}$, involution $\sigma_x := \bigl(\begin{smallmatrix} 0 & 1 \\ 1 & 0 \end{smallmatrix}\bigr)$, and rational velocity-addition law $s_1 \oplus s_2 := \frac{s_1 + s_2}{1 + s_1 s_2}$ on $(-1, 1) \subset \mathbb{F}$. Over any ordered field $\mathbb{F}$ (without logarithms, $\cosh$, $\sinh$, or $\mathbb{R}$), a forward discrete coupled morphism is generated directly by
\[
  r(s) \;:=\; I_2 + s\sigma_x \;=\; \begin{pmatrix} 1 & s \\ s & 1 \end{pmatrix}
  \qquad \bigl(s \in (0, 1) \subset \mathbb{F}\bigr),
\]
contracting $Q$ by $\det r(s) = 1 - s^2 \in (0, 1)$ inside an inverse-free causal cone compression semigroup (in the lineage of Birkhoff's projective cone contractions and Olshanski's causal semigroups \cite{birkhoff1957extensions,olshanski1981invariant}), whereas the time-symmetric rational Cayley transform
\[
  g_{\mathrm{Cay}}(u) \;:=\; (I_2 - u\sigma_x)^{-1}(I_2 + u\sigma_x)
  \;=\; \frac{1}{1 - u^2}\begin{pmatrix} 1 + u^2 & 2u \\ 2u & 1 + u^2 \end{pmatrix}
  \qquad \bigl(u \in (-1, 1) \subset \mathbb{F}\bigr)
\]
sits at the reversible Lie-group boundary $\det g_{\mathrm{Cay}}(u) = 1$.

\begin{theorem}[Reversible $SO^+(1, 1, \mathbb{F})$ versus Causal Cone Compression Semigroup]
\label{thm:part5-cone-compression-semigroup}
Over any linear ordered field $(\mathbb{F}, +, \cdot, \le)$:
\leavevmode
\begin{enumerate}[label=\textup{(\arabic*)},leftmargin=2em,itemsep=2pt]
  \item \emph{Transcendental-free reversible Lorentz group:} For all $u, u_1, u_2 \in (-1, 1) \subset \mathbb{F}$, $g_{\mathrm{Cay}}(u) \in SO^+(1, 1, \mathbb{F})$ satisfies $\det g_{\mathrm{Cay}}(u) = 1$, preserves $Q(g_{\mathrm{Cay}}(u)(w, a)) = Q(w, a)$ identically, composes as $g_{\mathrm{Cay}}(u_1)g_{\mathrm{Cay}}(u_2) = g_{\mathrm{Cay}}(u_1 \oplus u_2)$ with $u_1 \oplus u_2 \in (-1, 1)$, and has inverse $g_{\mathrm{Cay}}(u)^{-1} = g_{\mathrm{Cay}}(-u)$ and identity $g_{\mathrm{Cay}}(0) = I_2$.
  \item \emph{Irreversible $(1 - s^2)$ contraction and cone locking:} For every $s \in (0, 1) \subset \mathbb{F}$, $\det r(s) = 1 - s^2 \in (0, 1)$ and $Q(r(s)(w, a)) = (1 - s^2)\,Q(w, a)$. In sum--difference coordinates $(u_+, u_-) = (w + a, w - a)$, $r(s)$ maps $(u_+, u_-) \mapsto ((1 + s)u_+, (1 - s)u_-)$, leaving $\mathcal{K}_+$ and both null rays $w = \pm a$ invariant while contracting $|u_-| / u_+$ on $\mathcal{K}_+$ ($u_+ > |u_-| \ge 0$) by $\frac{1 - s}{1 + s} \in (0, 1)$ (strictly whenever $u_- \neq 0$).
  \item \emph{Closure as an inverse-free compression semigroup:} Pairs satisfy $r(s_1)r(s_2) = (1 + s_1 s_2)\,r(s_1 \oplus s_2)$ with $s_1 \oplus s_2 \in (0, 1)$. Hence
  \[
    \mathcal{S}_{\mathrm{comp}}(\mathbb{F})
    \;:=\; \bigl\{\lambda\,r(s) : \lambda \in \mathbb{F},\ \lambda > 0,\ s \in (0, 1),\ \lambda^2(1 - s^2) < 1\bigr\}
  \]
  is closed under multiplication, contains every forward generator $r(s)$ ($s \in (0, 1)$), contains neither $I_2$ nor any inverse $X^{-1}$ of its elements, and contracts $Q$ strictly at every step ($\det(\lambda r(s)) = \lambda^2(1 - s^2) \in (0, 1)$).
\end{enumerate}
\end{theorem}

Theorem~\ref{thm:part5-cone-compression-semigroup} reveals why passing from reversible midpoint dynamics ($g_{\mathrm{Cay}}(u) \in SO^+(1, 1, \mathbb{F})$) to finite forward steps ($r(s) \in \mathcal{S}_{\mathrm{comp}}(\mathbb{F})$) is a sharp algebraic phase transition: both share the same velocity-addition law $s_1 \oplus s_2$, yet the factor $(1 - s^2) \in (0, 1)$ destroys invertibility and locks trajectories irreversibly onto the aligned null cone $w = \pm a$ (realized concretely by~\eqref{eq:ch15-relu-hyperbolic-contraction} in Main Theorem~I\textup{(1)} with $s = \eta\|u_{\mathrm{par}}\|_2 \in (0, 1)$ on each active cone).

\begin{example}[Cone Compression in $\mathcal{S}_{\mathrm{comp}}(\mathbb{Q})$ vs.\ Cayley Reversibility in $SO^+(1, 1, \mathbb{Q})$]
\label{ex:part5-cayley-vs-ratchet}
Over $\mathbb{F} = \mathbb{Q}$, start from the interior timelike vector $(w_0, a_0) = (2, 0) \in \mathcal{K}_+ \subset \mathbb{Q}^2$, which has Lorentz quadratic value $Q(2, 0) = 4$ and maximal null-cone projective distance $|u_-|/u_+ = |2 - 0|/(2 + 0) = 1$:
\begin{itemize}[leftmargin=1.8em,itemsep=2pt,topsep=2pt]
  \item \emph{Reversible Cayley group action ($u = \frac{1}{2}$):} Applying $g_{\mathrm{Cay}}(\frac{1}{2}) = \bigl(\begin{smallmatrix} 5/3 & 4/3 \\ 4/3 & 5/3 \end{smallmatrix}\bigr) \in SO^+(1, 1, \mathbb{Q})$ yields $(w_1, a_1) = (\frac{10}{3}, \frac{8}{3})$, preserving $Q(\frac{10}{3}, \frac{8}{3}) = \frac{100 - 64}{9} = 4 = Q(2, 0)$ identically and returning to $(2, 0)$ under $g_{\mathrm{Cay}}(-\frac{1}{2}) \in SO^+(1, 1, \mathbb{Q})$.
  \item \emph{Irreversible semigroup compression ($s = \frac{1}{2}$):} Applying $r(\frac{1}{2}) = \bigl(\begin{smallmatrix} 1 & 1/2 \\ 1/2 & 1 \end{smallmatrix}\bigr) \in \mathcal{S}_{\mathrm{comp}}(\mathbb{Q})$ yields $(w_1, a_1) = (2, 1)$, strictly contracting the quadratic form to $Q(2, 1) = 3 = (1 - \frac{1}{4})\cdot 4$ and cutting projective distance from the null ray $w = a$ three-fold to $|2 - 1|/(2 + 1) = \frac{1}{3}$. Iterating $k$ steps gives $r(\frac{1}{2})^k(2, 0)^\top = \bigl((\frac{3}{2})^k + (\frac{1}{2})^k,\; (\frac{3}{2})^k - (\frac{1}{2})^k\bigr)^\top$, driving $Q = 4(\frac{3}{4})^k$ and $|u_-|/u_+ = 3^{-k}$ toward $w = a$ in pure rational arithmetic, while the matrix inverse $r(\frac{1}{2})^{-1} = \frac{4}{3}\bigl(\begin{smallmatrix} 1 & -1/2 \\ -1/2 & 1 \end{smallmatrix}\bigr)$ has $\det = \frac{4}{3} > 1$ and lies strictly outside $\mathcal{S}_{\mathrm{comp}}(\mathbb{Q})$.
\end{itemize}
In Book~I, this exact semigroup action governs the $1 : 1$ equal-rate co-evolution of readout and hidden weights on each active half-space in Main Theorem~I\textup{(1)} (Theorem~\ref{thm:ch15-unfrozen-euler-ratchet}\textup{(1)},~\eqref{eq:ch15-relu-hyperbolic-contraction}).
\end{example}

\paragraph{The $r = 1$ versus $r \ge 2$ non-commutative boundary.}
A final two-line calculation over $\mathbb{F}$ separates scalar rank-$1$ convergence from matrix-valued ($r \ge 2$) convergence.

\begin{proposition}[Scalar Commutativity at $r = 1$ vs.\ Anisotropic Amplification at $r \ge 2$]
\label{prop:part5-r1-vs-r2-noncomm-boundary}
Over any linear ordered field $(\mathbb{F}, +, \cdot, \le)$:
\leavevmode
\begin{enumerate}[label=\textup{(\arabic*)},leftmargin=2em,itemsep=2pt]
  \item \emph{Rank-$1$ commutativity:} For all $R \in \mathbb{F}_{>0}$ and $K \in \mathbb{F}$, $R K R^{-1} = K$ identically; positive rescalings preserve sign and magnitude of every rank-$1$ operator.
  \item \emph{Rank $r \ge 2$ anisotropic conjugation defect:} For every $L \in \mathbb{F}$ with $L > 1$ and $r \ge 2$, let $R := \mathrm{diag}(L, 1, \dots, 1) \succ 0$ and $K := \frac{1}{2}\bigl(\begin{smallmatrix} 1 & 1 \\ 1 & 1 \end{smallmatrix}\bigr) \oplus 0_{r-2} \succeq 0$. Then the leading $2 \times 2$ block satisfies
  \[
    (R K R^{-1})_{\le 2} \;=\; \frac{1}{2}\begin{pmatrix} 1 & L \\ L^{-1} & 1 \end{pmatrix},
    \qquad
    (R K R^{-1})\,e_2 \;=\; \Bigl(\frac{L}{2},\, \frac{1}{2},\, 0, \dots, 0\Bigr)^\top,
  \]
  its symmetric part has strictly negative leading minor $\det\bigl(\Sym(R K R^{-1})_{\le 2}\bigr) = -(L - L^{-1})^2 / 16 < 0$, $v := (1, -1, 0, \dots, 0)^\top$ yields $v^\top (R K R^{-1}) v = -(L - 1)^2 / (2L) < 0$, and whenever $L > 2$, $((R K R^{-1})e_2)^\top((R K R^{-1})e_2) = (L/2)^2 + \frac{1}{4} > 1 = e_2^\top e_2$.
\end{enumerate}
\end{proposition}

Proposition~\ref{prop:part5-r1-vs-r2-noncomm-boundary} isolates the pure algebraic mechanism behind the dichotomy in Main Theorem~I (Theorem~\ref{thm:ch15-unfrozen-euler-ratchet}): positive-semidefinite coupling $K \succeq 0$ survives arbitrary positive scalar rescalings at $r = 1$, yet turns strictly indefinite under diagonal anisotropy $R$ once $r \ge 2$, explaining why rank-$1$ binary Ratchet closure needs no cone assumption whereas $r \ge 2$ multiclass quenching requires bilateral Loewner cone retention (Theorem~\ref{prop:ch10-bilateral-cones-horizon}). All proofs for Section~\ref{sec:borel-schur-semigroups} appear in Appendix~\ref{app:proofs}.

\input{chapters/ch18_limit_purged_calculus/s05_finite_step_phenomena}
\input{chapters/ch18_limit_purged_calculus/s06_scope_and_bibliographical_notes}

%% file: chapters/ch18_limit_purged_calculus/s05_finite_step_phenomena.tex
\subsection{Worked Neural Realization and Four-Way Correspondence}
\label{sec:contagion-zoo}

Stepping back across Chapters~\ref{sec:contagion-infinity}--\ref{sec:part5-scale-native-positioning} answers the overarching question of Book~II: \emph{why do these four algebraic and polyhedral structures correspond one-for-one to the driving mechanisms of finite-width neural generalization?} The four standard workhorses of smooth analysis---Leibniz derivations, asymptotic boundary limits, orthogonal $O(r)$ spectral decomposition, and reversible diffeomorphism flows ($\det = 1$)---were built for smooth, isotropic, conservative continua. In a discrete hierarchical adaptive system, each of those four classical defaults projects away one of the four active engines of learning, and each structure of \emph{Scale-Native Analysis} supplies its exact finite-scale carrier:
\begin{enumerate}[label=\textup{(\arabic*)},leftmargin=2.2em,itemsep=2pt]
  \item \emph{Non-derivation Carry cochains $\leftrightarrow$ kink rectification and schedule holonomy:} Retaining $(\delta f)(\delta g)$ in $(T^{(2)}(M), \star)$ carries symmetric variance/kink rectification ($\Sym$) and skew batch-order saddle escape ($\Skew$), which collapse under Leibniz abelianization $\pi_{\mathrm{ab}}$.
  \item \emph{Interior operating polytopes $\leftrightarrow$ coexistence of drift and birth clocks:} Linear drift ($\eta T$) and quadratic birth ($\eta^2 T$) coexist inside a compact log-tropical interior ($\mathrm{rec}(P) = \{0\}$), whereas $0/\infty$ scaling limits delete a facet onto an unbounded recession ray.
  \item \emph{Split-Borel $B(r, \mathbb{F})$ flags $\leftrightarrow$ hierarchical coarse-to-fine shear cancellation:} Sequential Schur heights $S_k(G) = \Delta_k(G)/\Delta_{k-1}(G)$ annihilate triangular inter-stage shear outside $\ker D\Phi \neq 0$, whereas isotropic $O(r)$ trace invariants inflate with upstream scale.
  \item \emph{Causal $(1 - s^2)$ cone semigroups $\leftrightarrow$ irreversible primal--dual locking:} Finite discrete chords contract indefinite layer imbalance by $\det r(s) = 1 - s^2 \in (0, 1)$ in $\mathcal{S}_{\mathrm{comp}}(\mathbb{F})$, whereas midpoint or infinitesimal flows sit on the reversible Lie-group boundary ($\det = 1$).
\end{enumerate}

The third correspondence also clarifies why a classical group remained a blind spot in deep-learning theory. In pure mathematics and statistics, the split Borel subgroup $B(r, \mathbb{F}) = T(r, \mathbb{F}) \ltimes U(r, \mathbb{F})$ \cite{borel1991linear}, the relative invariance of leading principal minors $\Delta_k(LGL^\top) = (\prod_{i=1}^k L_{ii}^2)\Delta_k(G)$ on $\Sym_r^+$ \cite{vinberg1963homogeneous,gindikin1964analysis,satokimura1977classification}, and square-root-free Gauss--Jacobi $LDL^\top$ / modified Cholesky innovation decompositions \cite{pourahmadi1999joint} are foundational classics. Machine-learning theory defaulted instead to orthogonal $O(r)$ eigenvalues because $O(r)$ is basis-isotropic, whereas $B(r)$ requires a fixed coordinate flag $V_1 \subset V_2 \subset \cdots \subset V_r$ (reordering axes changes $S_k(G)$). What turns $B(r, \mathbb{F})$ from a coordinate-dependent device into the native gauge group of hierarchical learning is the structural union of three facts from Book~I: \emph{first}, the Data-DAG~\textup{(\textbf{T1})} and coarse-to-fine margin opening physically determine a canonical flag rather than an unordered point cloud; \emph{second}, inter-stage interference acts precisely along the unipotent radical $U(r, \mathbb{F})$, so $S_k(G)$ eliminates upstream shear identically outside $\ker D\Phi \neq 0$ without global $G^{-1}$ where $O(r)$-traces $(\tr G)^{r-1}$ collapse; and \emph{third}, stopping at rational $LDL^\top$ rather than irrational Cholesky $LL^\top$ closes Positivstellensatz sum-of-squares certificates and polynomial Matrix AM--GM over arbitrary linear ordered fields $\mathbb{F}$ (\textbf{Tier~I}).

Tables~\ref{tab:limit-purge-comparison} and~\ref{tab:emergent-zoo} record Book~I (Parts~I--IV) systematically as the worked neural realization of all four structures. Every asymptotic limit maps to an explicit abelianization quotient or tropical boundary degeneration (Table~\ref{tab:limit-purge-comparison}), and every finite-scale mechanism powering Book~I occupies an exact algebraic slot inside $\ker\pi_{\mathrm{ab}}$, $\mathcal{S}_{\mathrm{comp}}$, or the discrete Ratchet Flow (Table~\ref{tab:emergent-zoo}), staying simultaneously active inside the interior operating polytope of Theorem~\ref{thm:part5-operating-window-triangle} (Figure~\ref{fig:infogeo-contagion}).

\begin{table}[ht]
\centering
\footnotesize
\setlength{\tabcolsep}{5pt}
\renewcommand{\arraystretch}{1.30}
\caption{Asymptotic-limit regimes and auxiliary idealizations classified by Proposition~\ref{thm:part5-forgetful-projection-noncomm}, Theorems~\ref{thm:5-1-contagion} and~\ref{thm:part5-operating-window-triangle}, and Corollary~\ref{cor:part5-width-depth-separation}: boundary degeneration, coupled variables, scaling obstruction, and the finite-scale structure.}
\label{tab:limit-purge-comparison}
\begin{tabular}{@{}>{\raggedright\arraybackslash}p{0.21\textwidth}>{\raggedright\arraybackslash}p{0.15\textwidth}>{\raggedright\arraybackslash}p{0.26\textwidth}>{\raggedright\arraybackslash}p{0.30\textwidth}@{}}
\toprule
Limit / Idealization & Coupled Variables & Scaling Obstruction & Finite-Scale Replacement \\
\midrule
Gradient flow\newline ($\eta \to 0$) & $(\eta, T)$ & $\eta^2 T \ge c_{\mathrm{birth}}$ vs.\newline $\varepsilon_{\mathrm{priv}}\eta T \le M_{\mathrm{mem}}$ & Restores $\ker\pi_{\mathrm{GF}}$: L\'evy escape, Nyquist cap, and tooth. \\
\addlinespace[3.5pt]
Infinite width\newline ($m \to \infty$) & $(m, \Delta w, s)$ & NTK: $m(\Delta w)^2$;\newline $1/m$: $m s$ vs.\ $m s^2$ & Preserves $1/k$ fiber floor and $1/\sqrt{m}$ pullback ignition. \\
\addlinespace[3.5pt]
Compositional Taylor\newline ($r, h \to 0$) & $(r, L)$ & $\widetilde{K}_L \ge K G^{2(L-1)}$;\newline $K_\ell = \infty$ at kinks & Ex-post $M \equiv 0$ chord-secant Carry (vs.\ ex-ante $\Lambda_{\ell+1:L}$ gap). \\
\addlinespace[3.5pt]
Infinite depth\newline ($L \to \infty$) & $(L, \rho_{\mathrm{dist}})$ & Plain: $L \le L_{\max}$;\newline Neural-ODE: $I + O(1/L)$ & Finite-step Carry and non-trivial $\beta/\rho^r < 1$ gain. \\
\addlinespace[3.5pt]
Global $G^{-1}$ and\newline diagonalization & $(G_{CC}, G_{CF})$ & Singular $\ker D\Phi \neq 0$\newline (no global $G^{-1}$) & Active-denominator sequential Schur quotients. \\
\addlinespace[3.5pt]
Uniform $\sup_\theta$ and\newline power sets & $(\Theta, m, \rho_{\mathrm{out}})$ & Empty-set mass in\newline $(1 + \rho_{\mathrm{out}})^m$ ($m\rho_{\mathrm{out}} < 1$) & Macro-valley pushout and integer $|S| \ge 1$ cut. \\
\bottomrule
\end{tabular}
\end{table}

Specifically, Table~\ref{tab:limit-purge-comparison} covers the $G_\gamma = 2$ gradient-flow cycle ($\Delta_\gamma = -1$ if both scales stay $\Theta(1)$, erasing $A_{\mathrm{Levy}}(\xi)\cdot[V_a, V_b]_{\mathrm{J}}$ in $\ker\pi_{\mathrm{GF}} = \{0\} \times (\Sym \oplus \Skew)$ so escape needs perturbations~\cite{arXiv:1312.6120}, sending $2/\lambda_{\max} \to +\infty$, and flattening $(1 - s^2)$), $1/\sqrt{m}$ NTK ($m(\Delta w)^2 \le C_{\mathrm{var}}$ vs.\ $\Delta w \ge c_{\mathrm{feat}}$) versus $1/m$ mean-field/$\mu$P~\cite{arXiv:1804.06561,arXiv:1805.00915,arXiv:2011.14522} ($m s = \Theta(1)$ vs.\ $m s^2 = \Theta(1)$, $\Delta_\gamma = 1$, retaining $\rho_0$ diversity while losing $\tau_k \ge 1/k$ of Definition~\ref{def:redundancy-tension} and ignition of Theorem~\ref{thm:hinge-fa-bn}), Taylor collapse versus Theorems~\ref{thm:2-1} and~\ref{thm:2-2}, Proposition~\ref{thm:5-4-kink}, and Corollary~\ref{cor:part5-compositional-taylor-collapse}, plain $L_{\max}$ (Theorem~\ref{thm:hinge-depth-ceiling}) versus $1/L$ Neural-ODE increments $\|h_\ell - h_{\ell-1}\| = O(1/L)$ (Corollary~\ref{cor:part5-width-depth-separation}\textup{(2)}), rational $LDL^\top$ Schur closure of finite $G_{CF}$, and spurious $\mathcal{H}_{\mathrm{sub}}(\rho_{\mathrm{out}})^{-1}$ width inflation (Theorem~\ref{thm:hinge-fa-bn}).

\begin{table}[ht]
\centering
\footnotesize
\setlength{\tabcolsep}{5pt}
\renewcommand{\arraystretch}{1.30}
\caption{Seven finite-scale phenomena of \emph{Scale-Native Analysis} mapped to their exact algebraic slots inside $\ker\pi_{\mathrm{GF}}$ or the discrete Ratchet architecture.}
\label{tab:emergent-zoo}
\begin{tabular}{@{}>{\raggedright\arraybackslash}p{0.23\textwidth}>{\raggedright\arraybackslash}p{0.22\textwidth}>{\raggedright\arraybackslash}p{0.18\textwidth}>{\raggedright\arraybackslash}p{0.29\textwidth}@{}}
\toprule
Finite-Scale Phenomenon & Algebraic Slot & Limit Projection & Role in the Framework \\
\midrule
Epoch holonomy and\newline L\'evy area & $\Skew(T^{(2)}(\mathbb{R}^M))$:\newline $A_{\mathrm{Levy}}\cdot[V_a, V_b]_{\mathrm{J}}$ & $\eta \to 0$:\newline $O(\eta^2)/O(\eta) \to 0$ & Drives non-gradient saddle escape and $\mathcal{R}_{\mathrm{comm}}$. \\
\addlinespace[3.5pt]
Nyquist stability\newline ceiling $2/\lambda_{\max}$ & $\Sym(T^{(2)})$\newline curvature wall & $\eta \to 0$:\newline ceiling $\to +\infty$ & Right vertical wall of the Operating Window Triangle. \\
\addlinespace[3.5pt]
Hyperbolic ratchet\newline tooth $(1 - s^2)$ & $\mathcal{S}_{\mathrm{comp}}(\mathbb{F})$\newline cone semigroup & $\eta \to 0$:\newline reverts to $1$ & Locks primal--dual alignment irreversibly across steps. \\
\addlinespace[3.5pt]
Nonsmooth $\JMk{k}$\newline kink Carry & $\Delta_\delta^{(k)}\sigma$ discrete\newline jet stencil & $\delta, h \to 0$:\newline zero off kinks & Fractional secant $(0, 1)$ and hat kernel $\max(\delta - |z|, 0)$. \\
\addlinespace[3.5pt]
Redundant-fiber\newline quantization floor & Fiber floor\newline $\tau_k \ge 1/k$ & $m \to \infty$:\newline $1/k \to 0$ & Separates discrete $k$-unit tension from continuum laws. \\
\addlinespace[3.5pt]
Space--time ratchet\newline dilution gain & Morphism ratio\newline $\beta/\rho^r < 1$ & NTK or ODE:\newline ratio $\to 1$ & Sustains macroscopic mean elevation across space--time. \\
\addlinespace[3.5pt]
Non-empty subset\newline cardinality floor & Integer count\newline $|S| \ge 1$ & Power-set\newline relaxation & Removes empty-set leakage for quasi-linear $m_*$. \\
\bottomrule
\end{tabular}
\end{table}

In reading order, the seven rows of Table~\ref{tab:emergent-zoo} trace to Example~\ref{ex:part5-holonomy-limit-erasure}, Theorems~\ref{thm:ch12-holonomy-saddle-escape} and~\ref{thm:part5-chen-holonomy-duality}, Proposition~\ref{thm:5-3-levy}, and~\eqref{eq:epoch-macro-step}; Theorems~\ref{thm:3-2-coupling} and~\ref{thm:part5-operating-window-triangle}; Chapter~\ref{sec:hyperbolic-coupled-chapter}; Proposition~\ref{thm:5-4-kink} ($\phi_+'' = 0$ a.e.); Definition~\ref{def:redundancy-tension} and Theorem~\ref{thm:3-5-redundant};~\eqref{eq:ratchet-metric-induction}, Definition~\ref{def:ratchet-metric-flow}, and Theorem~\ref{prop:ch10-ratchet-metric-algebra}; and Theorem~\ref{thm:hinge-fa-bn} (eliminating $\mathcal{H}_{\mathrm{sub}}(\rho_{\mathrm{out}})^{-1}$ leakage).

Evaluating a Discrete Ratchet Flow morphism $\mathcal{F} = (W_0, \rho, \beta) : S_1 \to S_2$ (Definition~\ref{def:ratchet-metric-flow}, Theorem~\ref{prop:ch10-ratchet-metric-algebra}) under the three singular-parameter projections summarizes why Part~III (Chapters~\ref{sec:ratchet-flow-semigroup}--\ref{sec:hyperbolic-coupled-chapter}) remains strictly discrete:
\begin{itemize}[leftmargin=1.8em,itemsep=3pt]
  \item \emph{Gradient-flow projection ($\eta \to 0$).} Rescaling $\mathcal{F}_\eta = I + \eta\mathcal{L} + \eta^2\mathcal{Q}$ by $1/\eta$ projects onto an infinitesimal generator $\frac{d}{dt}$ (dropping $\ker\pi_{\mathrm{GF}}$), breaking type compatibility with discrete spatial propagation $\ell \mapsto \ell + 1$, reverting $(1 - s^2) = 1 - O(\eta^2)$ to reversible conservation, erasing $A_{\mathrm{Levy}}(\xi)\cdot[V_a, V_b]_{\mathrm{J}}$ holonomy escape (Theorem~\ref{thm:ch12-holonomy-saddle-escape}\textup{(2)}), and sending $2/\lambda_{\max}$ to $+\infty$.
  \item \emph{Infinite-width projections ($m \to \infty$).} Under $1/\sqrt{m}$ NTK scaling, coherent shear shrinks relative to $\|A_{\ell+1}(0)\|_{\mathrm{op}}$, sending $(\rho, \beta) \to (1, 1)$, $\mathcal{F} \to \mathrm{id}_S$, and $\beta/\rho^r \to 1$ in~\eqref{eq:ratchet-metric-induction}. Under $1/m$ mean-field scaling, $\Delta w = \Theta(1)$ persists, yet both the discrete $1/k$ quantization floor and $1/\sqrt{m}$ pullback ignition collapse (Corollary~\ref{cor:part5-width-depth-separation}\textup{(1)}).
  \item \emph{Infinite-depth projections ($L \to \infty$).} Plain stacks hit $L_{\max}$ (Theorem~\ref{thm:hinge-depth-ceiling}\textup{(1)}) and $1/L$ Neural-ODE scaling drives $\rho \to 1$, discarding inter-layer Carry (Corollary~\ref{cor:part5-width-depth-separation}\textup{(2)}). By contrast, unattenuated $\alpha_{\mathrm{skip}} = \beta_{\mathrm{skip}} = 1$ residual stacks contract relative transverse-to-coherent distortion as $(c_{\mathrm{trans}}/\lambda_{\mathrm{coh}})^{2(L-1)}$ (up to the Stage-$1$ factor) under $c_{\mathrm{trans}} < \lambda_{\mathrm{coh}}$ in the pure-transverse specialization $\eta_{\mathrm{c}} = b_1 = 0$ (whereas uniform plain stacks satisfy $\lambda_{\mathrm{coh}} \le a_{\parallel} \le \lambda_+^{\mathrm{Per}}$, suppressing off-diagonal cross-leakage across finite $2 \le L \le L_{\max}$ via small $\eta_{\mathrm{c}}^2$), and yield geometric contraction $(\lambda_{\mathrm{ub}}/\lambda_{\mathrm{coh}})^{2(L-1)}$ on residual/skip branches ($\alpha_{\mathrm{skip},\ell} > 0$) whenever an upper-bound envelope $\lambda_{\mathrm{ub}} > \max(a, c_{\mathrm{trans}})$ satisfies $\lambda_+^{\mathrm{Per}} < \lambda_{\mathrm{ub}} < \lambda_{\mathrm{coh}}$ (Proposition~\ref{prop:ch16-wall2-eintra}).
\end{itemize}

\begin{remark}[Continuum Degeneration of Ratchet Flow]
\label{rem:ratchet-limit-degeneration}
Keeping $(\eta, T)$ inside the Operating Window Triangle (Theorem~\ref{thm:part5-operating-window-triangle}) while retaining finite $m$, finite $L$, and finite kink width $\delta, h > 0$ preserves non-degenerate Ratchet Flow morphisms ($\beta < \rho^r$) across both space and time under directed composition.
\end{remark}

%% file: chapters/ch18_limit_purged_calculus/s06_scope_and_bibliographical_notes.tex
\subsection{Technical Positioning and Three-Tier Algebraic Stratification}
\label{sec:contagion-gronwall-loo}

Section~\ref{sec:contagion-zoo} mapped Parts~I--IV onto the four universal algebraic structures of \emph{Scale-Native Analysis}. Here we contrast our governing equations directly against four neighboring mathematical traditions and summarize the three-tier algebraic stratification of the theory's mathematical apparatus (Table~\ref{tab:algebraic-closure-tiers}).

\subsubsection*{Equation-Level Comparison with Four Neighboring Paradigms}

\paragraph{1.\ Finite-width $1/m$ NTK hierarchies and asymptotic expansions.}
Beyond strict infinite-width Neural Tangent Kernel (NTK) limits \cite{arXiv:1806.07572,arXiv:1812.07956} and $\Theta(1)$ feature-learning mean-field or $\mu$P limits \cite{arXiv:1804.06561,arXiv:1805.09545,arXiv:1805.00915,arXiv:2011.14522}, perturbative finite-width theories explicitly compute finite-$m$ and finite-$L/m$ corrections: Hanin--Nica \cite{hanin2020finite} quantify depth-to-width variance fluctuations of the NTK, Huang--Yau \cite{huang2020dynamics} close the neural tangent hierarchy of higher-order kernel dynamics, and Roberts--Yaida--Hanin \cite{arXiv:2106.10165} organize $1/m$ corrections systematically through connected cumulants of a perturbative effective field theory. Structurally, those frameworks expand around a reference $m \to \infty$ Gaussian kernel $\Theta^{(0)} = \lim_{m\to\infty}\Theta_m$ and track asymptotic cumulants of an ensemble,
\begin{equation*}
  \begin{aligned}
    \Theta_m(t) &\;=\; \Theta^{(0)} + \frac{1}{m}\Theta^{(1)}(t) + O\!\left(\frac{1}{m^2}\right)
      \quad\text{($1/m$ expansion around $m = \infty$)} \\
    \text{vs.}\quad S_{F|C}(G) &\;=\; G_{FF} - G_{CF}^\top G_{CC}^{-1} G_{CF}
      \quad\text{(exact finite-$m$ Schur quotient),}
  \end{aligned}
\end{equation*}
where leading-order control typically assumes non-degenerate limiting kernels and smooth continuum moments. By contrast, this monograph neither expands around $m = \infty$ nor diagonalizes a limiting kernel. Theorem~\ref{thm:hinge-fa-bn} controls a single data-blind Rademacher realization directly at finite integer width $m \ge m_*(k, r_{\mathrm{task}}, \delta)$ by enforcing non-empty integer subset cuts $|S| \ge 1$---removing the spurious empty-set mass inside $(1 + \rho_{\mathrm{out}})^m$ that inflates $\mathcal{H}_{\mathrm{sub}}(\rho_{\mathrm{out}})^{-1}$ whenever $m\rho_{\mathrm{out}} < 1$ (Table~\ref{tab:limit-purge-comparison}). Simultaneously, Part~III's sequential Schur heights $S_k(G)$ (Definition~\ref{def:ch10-sequential-schur}) remove finite-$m$ cross-correlation $G_{CF} \neq 0$ identically by rational $LDL^\top$ elimination over the open active block $G_{CC} \succ 0$, remaining exact across rank birth even where $G_{FF}$ is singular and without invoking $m \to \infty$ orthogonalization.

\paragraph{2.\ Geometric numerical integration, backward error analysis, and modified equations.}
In classical numerical analysis, Hairer--Lubich--Wanner backward error analysis \cite{hairer2006geometric} associates a discrete integrator at step size $\eta$ to a formal modified differential equation matching discrete trajectories up to high-order asymptotic remainders. Barrett--Dherin \cite{arXiv:2009.11162} and Smith--Dherin--Barrett--De \cite{smith2021origin} apply this viewpoint powerfully to full-batch and mini-batch SGD, identifying the $O(\eta)$ implicit-regularization drift $-\frac{\eta}{4}\nabla\|\nabla\mathcal{L}\|_2^2$ and mini-batch ordering/variance corrections on smooth landscapes. Formally, that paradigm embeds discrete steps into a smooth $\eta \to 0$ power series:
\begin{equation*}
  \begin{aligned}
    \dot{\theta}
      &\;=\; -\nabla\mathcal{L}(\theta) - \frac{\eta}{4}\nabla\|\nabla\mathcal{L}(\theta)\|_2^2 + O(\eta^2)
      \quad\text{(modified ODE, $\eta \to 0$)} \\
    \text{vs.}\quad \theta_K(\xi) - \theta_0
      &\;=\; S(\xi)\!\cdot\!V + \Sym C(\xi)\!\cdot\!JV + A_{\mathrm{Levy}}(\xi)\!\cdot\![V,V]_{\mathrm{J}} + R_{\ge 3}
      \quad\text{(fixed $\eta$),}
  \end{aligned}
\end{equation*}
The two constructions part ways at two exact obstructions. First, backward error analysis relies on bounded higher derivatives of the vector field: across a nonsmooth kink of stencil width $h$, effective Lipschitz and curvature constants blow up as $O(1/h)$, and inserting a single local $C^{1,1}$ Taylor link collapses the certified trust radius to $r_{\max} = 0$ (Proposition~\ref{thm:3-6-separation}\textup{(1)}), amplifying depth-$L$ horizons geometrically (Corollary~\ref{cor:part5-compositional-taylor-collapse}). Second, formal $\eta \to 0$ series discard the finite Nyquist stability wall $2/\lambda_{\max}$ and convert discrete $(1 - s^2)$ hyperbolic contractions of Chapter~\ref{sec:hyperbolic-coupled-chapter} into continuous approximations. By contrast, Theorem~\ref{thm:part5-chen-holonomy-duality}~\eqref{eq:part5-chen-holonomy} adapts the step-$2$ Chen--Fliess signature \cite{chen1977iterated,lyons1998rough} directly to finite batch-schedule sequences $\xi \subset \mathbb{R}^M$ coupled to arbitrary vector fields $V_a$ and chord-secant operators $J_b(\theta_0)$ at fixed $\eta > 0$, requiring zero differentiability and retaining the exact closed-form remainder $R_{\ge 3}(\xi; \theta_0)$ so that schedule reversal $\xi \mapsto \mathrm{rev}\,\xi$ isolates $2\sum_{a<b} A_{\mathrm{Levy}}(\xi)_{ab}[V_a, V_b]_{\mathrm{J}}(\theta_0)$ identically.

\paragraph{3.\ Nonsmooth analysis, Clarke subdifferentials, and conservative fields.}
For piecewise-smooth networks, Clarke generalized gradients \cite{clarke1983optimization} ($\partial_C\sigma(z) = \operatorname{co}\{\lim_{u\to z} \sigma'(u) : u \notin \Omega_\sigma\}$) and Bolte--Pauwels conservative set-valued fields \cite{bolte2021conservative} supply the standard infinitesimal foundation for chain rules across activation kinks. Because both objects are defined by $h \to 0^+$ pointwise limits on $0$-chains, three finite-scale phenomena distinguish them from our $1$-cochain stencil calculus:
\begin{enumerate}[label=\textup{(\alph*)},leftmargin=2.2em,itemsep=1.5pt,topsep=2pt]
  \item \emph{Kink curvature:} pointwise second derivatives vanish almost everywhere ($\phi_+'' = 0$ a.e.), whereas Kink-Crossing Carry (Proposition~\ref{thm:5-4-kink}) captures the exact tent switching kernel $\Delta_\delta^2\phi_+(z) = \max(\delta - |z|, 0)$ directly at fixed finite $\delta > 0$ without distributional smearing.
  \item \emph{Symmetry-saddle breakout:} at exact parity symmetry ($z_2 = 0$), zero-convention pointwise subgradients on $\phi_+ \in \JMk{3}$ ($\mathbf{1}_{0 > 0} = 0$) stall identically at $t = 0$, whereas the width-$2h$ $1$-cochain interval evaluation $\bar{S}_{\mathrm{sym},\phi_+,h}(0) = \frac{1}{2}$ pairs $\delta\phi_+$ directly with $[-h, +h]$ to trigger step-$1$ breakout in Theorem~\ref{thm:init-necessity-sufficiency}.
  \item \emph{Non-monotone smooth ramps:} activations such as $\mathrm{SiLU}$, $\mathrm{GELU}$, and $\mathrm{Mish}$ suffer negative local slopes inside a bounded dip zone, yet enter uniformly into the quasi-monotone class $\JMk{3}^{\mathrm{qm}}(\varepsilon_{\mathrm{dip}})$ via forward-difference floors $\Delta_h^{(1)}\sigma(z) \ge -\varepsilon_{\mathrm{dip}}h$~\eqref{eq:canonical-jm-qm} and active $\Delta_h^{(3)}\sigma$ mother-wavelet packets (Proposition~\ref{rem:ch7-forward-diff-witnesses}).
\end{enumerate}
Because finite-spread state transitions pair natively with $1$-chains $[z - h, z + h]$ rather than measure-zero points $\{z\}$, the symmetric interval evaluation $\bar{S}_{\mathrm{sym},\sigma,h}(z) = \bigl(\sigma(z + h) - \sigma(z - h)\bigr)/(2h)$ is the canonical cochain operator across kinks; it coincides identically with the unit slope on kink-free active $\JMk{3}$ cones and matches the sign of the slope on smooth monotone $\JMk{2}$ anchors such as $\tanh$ at $z_2 = 0$ (Theorem~\ref{thm:init-necessity-sufficiency}).

\paragraph{4.\ Kohlenbach proof mining and quantitative metastability.}
Proof mining \cite{kohlenbach2008proofmining} systematically extracts explicit computable bounds, moduli of uniqueness, and Herbrand/metastability rates from classical proofs built on $\forall\varepsilon > 0\,\exists R$ or sequential-compactness premises, converting ineffective existence statements into constructive finite-horizon estimates. Our discipline shares that constructive finite-scale ethos, yet reverses the order of specification: rather than assuming qualitative asymptotic vanishing ($\lim_{R\to\infty}\varphi(R) = 0$ or $\lim_{m\to\infty}\psi(m) = 0$) and unwinding quantifiers post hoc, Proposition~\ref{thm:part5-finite-window-separation} and Definitions~\ref{def:intro-jet-mother}\textup{(3)} and~\ref{def:bregman-margin-loss-class}\textup{(iii)} formulate both model and loss axioms directly as single-cutoff finite-window ratios,
\begin{equation*}
  \varphi_{\mathrm{tail}}(Z_{\mathrm{cut}}) \;\le\; c\,\kappa_k,
  \qquad
  \psi_{\mathrm{quench}}(M_{\mathrm{cap}}) \;\le\; \varepsilon_{\mathrm{cap}},
\end{equation*}
which remain valid even when asymptotic floors stay strictly positive ($\varepsilon_\infty, \varepsilon_{\mathrm{goal}} > 0$; Proposition~\ref{thm:part5-finite-window-separation}\textup{(2)}). At any fixed target accuracy $\varepsilon_{\mathrm{goal}}$, a single-cutoff inequality with a positive asymptotic floor suffices on its own, whereas discharging theorem families across arbitrary $\varepsilon_{\mathrm{goal}} \in (0, \pi_{\min}/2]$ on concrete activations and losses uses the closed-form computable moduli $Z_{\mathrm{cut}}(\varepsilon_{\mathrm{cut}})$ of Proposition~\ref{rem:ch7-forward-diff-witnesses} and $M_*(\varepsilon_{\mathrm{cap}})$ of Proposition~\ref{prop:ch13-exponential-vs-quadratic} to supply that finite cutoff. Across Book~I, finite-stencil kink Carry, two-batch holonomy escape, rational Schur cancellation, and Main Theorem~I's $1 : 1$ equal-rate positively homogeneous $\JMk{3}$ and $(h_{\mathrm{jet}}, h_{\mathrm{back}})$-decoupled bilateral-cone closures (Theorem~\ref{thm:ch15-unfrozen-euler-ratchet}) operate directly at matched finite ratios, complemented by Theorem~\ref{thm:ch10-autonomous-m2-cesgd}, which establishes autonomous all-layer single-stencil epoch closure across general $\JMk{k}^{\mathrm{qm}}(\varepsilon_{\mathrm{dip}})$ (whose isotropic Euclidean norm-ball bounding yields conservative witness constants in Table~\ref{tab:ch15-constant-dictionary} motivating bilateral-cone closure; sharpening those prefactors is posed in Section~\ref{sec:conclusion-open}).

\subsubsection*{Three-Tier Algebraic Stratification}

Across Books~I and~II, the mathematical apparatus sorts naturally into three nested algebraic tiers according to the axioms required on the ground ring or field (Table~\ref{tab:algebraic-closure-tiers}): a universal commutative-ring and linear-ordered-field core using $\{+, -, \times, \div, \le\}$ alone, a real-closed radical layer (where Tarski's quantifier-elimination decidability applies), and a transcendental and Borel-measure outer interface.

\begin{table}[ht]
\centering
\footnotesize
\setlength{\tabcolsep}{5pt}
\renewcommand{\arraystretch}{1.28}
\caption{Three-tier algebraic stratification of the monograph's mathematical apparatus, distinguishing the universal ordered-field core (\textbf{Tier~I}) from real-closed radical decidability (\textbf{Tier~II}) and transcendental/Borel outer interfaces (\textbf{Tier~III}).}
\label{tab:algebraic-closure-tiers}
\begin{tabular}{@{}>{\raggedright\arraybackslash}p{0.20\textwidth}>{\raggedright\arraybackslash}p{0.22\textwidth}>{\raggedright\arraybackslash}p{0.31\textwidth}>{\raggedright\arraybackslash}p{0.19\textwidth}@{}}
\toprule
Tier & Permitted Apparatus & Representative Results & Primary Locations \\
\midrule
Tier~I:\newline Comm.\ ring $R$ /\newline ordered field $\mathbb{F}$ & $\{+, -, \times, \div, \le\}$;\newline rational field ops only;\newline no roots or limits & Carry cochain $T^{(2)}(M)$, $S_k(G)$ $LDL^\top$ SOS, $(\tr(AB))^r \ge r^r\det A\det B$, $g_{\mathrm{Cay}}$ vs.\ $\mathcal{S}_{\mathrm{comp}}$, rational $\mathrm{SNR}_T^{-1}$ & Chs.~\ref{sec:ratchet-flow-semigroup}, \ref{sec:contagion-infinity}, \ref{sec:part5-scale-native-positioning}\newline (Prop.~\ref{prop:ch16-snr-bridge} over $\mathbb{R}$) \\
\addlinespace[3.5pt]
Tier~II:\newline Real-closed / radical & Square \& odd roots;\newline Tarski decidability;\newline Rayleigh / singular floors & $\|\cdot\|_2, \|\cdot\|_{\mathrm{op}}$, $\sigma_{\min}(X_{\mathrm{val}})$,\newline Perron root $\lambda_+^{\mathrm{Per}}$, and\newline homog.\ $\JMk{3}$ $(1 - \eta^2\|u\|_2^2)$ teeth & Chs.~\ref{sec:antilazy-ratchet-metric}--\ref{sec:ratchet-enclosure-chapter},\newline Thm.~\ref{thm:ch15-unfrozen-euler-ratchet}\textup{(1)}, Prop.~\ref{prop:ch16-wall2-eintra} \\
\addlinespace[3.5pt]
Tier~III:\newline Transcendental / Borel & Complete $\mathbb{R}$, $\exp/\log/\mathrm{erf}$,\newline Borel laws $\pi$ on $\mathbb{R}^d$ & Softmax/CE, Rademacher MGF,\newline $\tanh/\mathrm{SiLU}/\mathrm{GELU}/\mathrm{Mish}$,\newline test expectation $\mathbb{E}_\pi$, $\log x_i$ & Chs.~\ref{sec:ch2}, \ref{sec:hyperbolic-coupled-chapter}, \ref{sec:hinge-optimize}--\ref{sec:ratchet-enclosure-chapter},\newline \ref{sec:finite-operating-windows} \\
\bottomrule
\end{tabular}
\end{table}

Every Tier~I statement---step-$2$ Carry cochains and the $\Sym \oplus \Skew$ cup-product split (Theorem~\ref{thm:part5-carry-cochain-algebra}), Farkas recession-cone duality in linear log-coordinates, sequential Schur heights and rational $LDL^\top$ Positivstellensatz sum-of-squares certificates (Theorem~\ref{thm:part5-borel-schur-sos}), polynomial Matrix AM--GM $(\tr(AB))^r \ge r^r\det A\,\det B$, reversible rational Cayley $SO^+(1, 1, \mathbb{F})$ versus irreversible compression $\mathcal{S}_{\mathrm{comp}}(\mathbb{F})$ (Theorem~\ref{thm:part5-cone-compression-semigroup}), the $r = 1$ versus $r \ge 2$ conjugation defect (Proposition~\ref{prop:part5-r1-vs-r2-noncomm-boundary}), and $0$-homogeneous $\mathrm{SNR}_T^{-1}$ readout cancellation (Proposition~\ref{prop:ch16-snr-bridge})---uses only $\{+, -, \times, \div, \le\}$, requiring neither $\mathbb{C}$, Hermitian spectral diagonalization, matrix square roots, nor unit-sphere compactness. Tier~I therefore holds under strictly weaker axioms than Tarski's real-closed decidability at Tier~II, whereas Tier~III enters solely where transcendental losses or activations ($\exp, \log, \mathrm{erf}$) or outer expectations $\mathbb{E}_\pi$ over continuous Borel probability measures on $\mathbb{R}^d$ are evaluated.

\paragraph{Finite-scale scope.}
The enclosure results of Part~IV admit arbitrary finite-second-moment Borel probability measures $\pi$ on $\mathbb{R}^d$ (Definitions~\ref{def:ch14-valley-test-dirichlet}--\ref{def:ch16-macro-valley-partition}), including compactly supported non-atomic laws on $[0,1]^d$ (Proposition~\ref{prop:ch16-effective-lipschitz-borel}), without $R \to \infty$ or $d \to \infty$ limits and without discarding kinks or $\ker D\Phi$ loci as null sets. Smooth-slice Principle~2 evaluations survive solely as explicit baseline comparisons, such as the $h \to 0^+$ recovery in Corollary~\ref{cor:3-1e-smooth-slice-recovery} and the comparison ODE of Chapter~\ref{sec:hinge-optimize}; meanwhile, the finite-stencil birth laws, unfrozen $1 : 1$ and decoupled-$(h_{\mathrm{jet}}, h_{\mathrm{back}})$ closures (Main Theorem~I, Theorem~\ref{thm:ch15-unfrozen-euler-ratchet}), $2^P \to C$ multimodal folding (Main Theorem~II, Theorem~\ref{thm:ch15-multimodal-power-folding}), and autonomous all-layer single-stencil epoch closure across general $\JMk{k}^{\mathrm{qm}}(\varepsilon_{\mathrm{dip}})$ (Theorem~\ref{thm:ch10-autonomous-m2-cesgd}) all hold limit-free at fixed $h, \eta > 0$ (Chapter~\ref{sec:conclusion} summarizes the full boundary of the trunk).

\paragraph{Bibliographical notes.}
Interpreting arithmetic carry as the $2$-cocycle of a central group extension over its single-digit abelianization originates with Isaksen \cite{isaksen2002cohomological}, of which Theorem~\ref{thm:part5-carry-cochain-algebra}\textup{(2)} is the bilinear module-tensor counterpart. Skew-symmetric path-area invariants originate with Paul L{\'e}vy's stochastic area \cite{levy1951wiener}, Chen's iterated path integrals \cite{chen1977iterated}, and Lyons's rough paths \cite{lyons1998rough}; Theorem~\ref{thm:part5-chen-holonomy-duality} adapts the step-$2$ Chen--Fliess signature to discrete batch-schedule space $\mathbb{R}^M$ coupled to arbitrary chord-secant vector fields. The relative invariance of leading principal minors $\Delta_k(LGL^\top) = (\prod_{i=1}^k L_{ii}^2)\Delta_k(G)$ under congruence by the split solvable Borel subgroup $B(r, \mathbb{F})$ and radical-free $LDL^\top$ elimination are classical prototypes in Gauss--Jacobi elimination, Borel--Chevalley algebraic group theory \cite{borel1991linear}, Vinberg--Gindikin homogeneous convex cones \cite{vinberg1963homogeneous,gindikin1964analysis}, Sato--Kimura prehomogeneous vector spaces \cite{satokimura1977classification}, and Pourahmadi's modified Cholesky innovation decomposition \cite{pourahmadi1999joint}; projective cone contractions and causal compression semigroups trace to Birkhoff \cite{birkhoff1957extensions} and Ol'shanskii \cite{olshanski1981invariant}, and first-order real-closed quantifier elimination to Tarski \cite{tarski1951decision}. Structure-preserving discrete calculus and modified-equation analyses trace to geometric numerical integration \cite{hairer2006geometric} and SGD implicit-regularization theory \cite{arXiv:2009.11162,smith2021origin}; nonsmooth generalized gradients and conservative fields trace to Clarke \cite{clarke1983optimization} and Bolte--Pauwels \cite{bolte2021conservative}; quantitative finite-bound extraction aligns with Kohlenbach's proof mining \cite{kohlenbach2008proofmining}. Finally, Theorems~\ref{thm:5-1-contagion} and~\ref{thm:part5-operating-window-triangle} and Corollary~\ref{cor:part5-width-depth-separation} contrast finite-scale neural dynamics against the neural tangent kernel \cite{arXiv:1806.07572}, lazy linearization \cite{arXiv:1812.07956}, finite-width $1/m$ hierarchies and expansions \cite{hanin2020finite,huang2020dynamics,arXiv:2106.10165}, mean-field limits \cite{arXiv:1804.06561,arXiv:1805.09545,arXiv:1805.00915}, and Maximal Update Parameterization \cite{arXiv:2011.14522}.

%% file: chapters/ch19_conclusion/index.tex
\section{Conclusion}
\label{sec:conclusion}

\input{chapters/ch19_conclusion/s01_what_has_been_established}
\input{chapters/ch19_conclusion/s02_what_made_the_resolution_possible}
\input{chapters/ch19_conclusion/s03_open_mathematical_problems}

%% file: chapters/ch19_conclusion/s01_what_has_been_established.tex
\subsection{What Has Been Established}
\label{sec:conclusion-pillars}

Standing as the volume-wide synthesis of \textbf{Book~I} (\emph{Jet Geometry and Ratchet Flow}, Chapters~\ref{sec:intro}--\ref{sec:necessity-sufficiency}) and \textbf{Book~II} (\emph{Scale-Native Analysis}, Chapters~\ref{sec:contagion-infinity}--\ref{sec:part5-scale-native-positioning}), this concluding chapter brings together both halves of the monograph: the finite-scale theory answering \emph{how a finite-width neural network started from unstructured random weights locks onto generalizable structure before memorizing sample noise} (Book~I), and the domain-independent algebraic and geometric toolkit extracted from that mechanism (Book~II). Every numbered statement across both books is proved in Appendix~\ref{app:proofs}, with its machine-checked Lean~4 formalization indexed in Appendix~\ref{app:lean-index}.

\paragraph{Where neural networks live (Book~I, Parts~I--II, Chapters~\ref{sec:jet-algebra}--\ref{sec:data-scaling}).}
Redundant parallel fibers~\textup{(\textbf{M1})} and nonsmooth activation kinks create singular rank-drop strata ($\ker D\Phi \neq 0$) where smooth Riemannian metrics vanish or blow up. Part~I builds parameter geometry directly through smoothness-free discrete second-jet composition, the Carry cochain group $T^{(2)}$, singular kernel filtrations, Metric Birth, and finite-$h$ multidimensional rank birth. Part~II pairs localized discrete-jet mother wavelets ($\sigma \in \JM$,~\textup{(\textbf{M2})}---spanning bounded $\JMk{2}$ sigmoids, piecewise-linear $\JMk{3}$ ramps, and curved $\JMk{3}^{\mathrm{qm}}$ activations) with an intrinsic Data Laplacian~\textup{(\textbf{T1})} across Dual Plancherel frames ($\Pi_s, \mathcal{Q}_r$). Without Gaussian input assumptions, Redundancy-Tension uncertainty, shear dilution, and Data-DAG subspace restriction separate low-frequency valley coherence from high-frequency sample scatter.

\paragraph{How neural networks act (Book~I, Part~III, Chapters~\ref{sec:ratchet-flow-semigroup}--\ref{sec:hyperbolic-coupled-chapter}).}
Part~III isolates \emph{Ratchet Flow} as standalone finite-dimensional matrix and convex algebra on primal--dual pairs $(H_{\mathrm{coh}} + H_\perp, V)$. Exact linear adjoint annihilation $V^\top(W_0 H_\perp) = 0$---extended across depth along flag-pullback subspaces $\widetilde{\mathcal{S}}_{\ell,\mathrm{coh}}$---eliminates inter-layer correlation interference without probabilistic independence or infinite-width Leave-One-Out shadow networks. Sequential Schur quotients $S_k(G_2) \ge \rho_k S_k(G_1)$, doubly shear-invariant Matrix AM--GM floors, $(1 - s^2)$ hyperbolic contractions, two-batch holonomy escape, and Bregman--margin self-quenching ($M_{\mathrm{cross}}$) lock opened modes positive-definite into a \emph{safe-denominator cascade}. Every step closes across heterogeneous widths in rational $LDL^\top$ arithmetic with zero eigenvalues or matrix square roots.

\paragraph{Why neural networks generalize (Book~I, Part~IV, Chapters~\ref{sec:hinge-optimize}--\ref{sec:necessity-sufficiency}).}
Below the Cross-Hessian Hinge depth ceiling $L_{\max}$ (Chapter~\ref{sec:hinge-optimize}), forward depth ($\ell \mapsto \ell + 1$) and finite-step training ($t \mapsto t + 1$) compose as two morphisms of one Ratchet Flow starting from $t = 0$ Rademacher initialization ($\mathbb{P}[\Omega_{\mathrm{good}}] \ge 1 - \delta_{\mathrm{init}}$).

The dynamical trajectory culminates in the two \textbf{Main Theorems of the Monograph} (Section~\ref{sec:ch15-unfrozen-ratchet}), uniting Parts~I--III on bare~\textup{(\textbf{M1})+(\textbf{M2})} stacks without hidden-layer freeze balls. \textbf{Main Theorem~I} (Theorem~\ref{thm:ch15-unfrozen-euler-ratchet}) proves phase-free $1 : 1$ equal-rate arrival from $t = 0$ on bias-free $2$-layer positively homogeneous $\phi_+ \in \JMk{3}$ opposing-class pairs, establishes conditional $(h_{\mathrm{jet}}, h_{\mathrm{back}})$-decoupled bilateral-cone closure across depth-$L$ multiclass stacks past Phase-Ib readout alignment, and proves the $O\bigl(m^2(1 + \Lambda_{\mathrm{goal}})^{-2}\bigr)$ quadratic-model step ceiling on bounded activations. \textbf{Main Theorem~II} (Theorem~\ref{thm:ch15-multimodal-power-folding}) proves that fixed-head data-blind Rademacher $2$-jet power amplification folds $2^P$ zero-centroid multimodal pockets onto $C$ class fibers with step-$0$ SNR dominance in $N = O\bigl(P(1 + \rho^2/R_U^2)\bigr)$ samples ($N_{\mathrm{tot}} = T_{\mathrm{amp}} N_{\mathrm{step}}$ across $T_{\mathrm{amp}} = O(\gamma^{-1}(\log(d/P) + 1))$ fresh batches) and drives an Era-$1 \to$ Era-$2$ coarse-to-fine self-quenching cascade. Complementing both, Theorem~\ref{thm:ch10-autonomous-m2-cesgd} establishes autonomous all-layer single-stencil epoch closure across general $\JMk{k}^{\mathrm{qm}}(\varepsilon_{\mathrm{dip}})$ (paired with Phase-$0$ contrast birth, Proposition~\ref{prop:ch15-phase-zero-birth}).

Chapter~\ref{sec:ratchet-enclosure-chapter} converts certified trajectory arrival into unseen-test accuracy via pathwise \emph{Ratchet Enclosure}, replacing hypothesis-space uniform suprema over $\Theta$ and fine cell meshes with uncut macro-valleys and the $2 \times 2$ anisotropic spatial filter. Across arbitrary finite-second-moment Borel laws $\pi$ on $\mathbb{R}^d$ (extending its size-independent finite-population algebraic trunk), unseen test risk is enclosed on both canonical class-fiber ($M_{\mathrm{val}} = C$) and wavelet-folded multimodal ($M_{\mathrm{val}} = 2^P + 1 \to C$) domains once $N \ge N_{\min}^{\mathrm{macro}}$; a sample threshold of $O(C\log(C/\delta_{\mathrm{data}}))$ suffices when $\sigma_{\parallel,\pi}^2 = 0$, plus a dimension-free contrast-SNR term~\eqref{eq:ch16-nmin-macro} when $\sigma_{\parallel,\pi}^2 > 0$ (Theorem~\ref{thm:ch10-unseen-test-generalization}, Proposition~\ref{prop:ch16-wall2-eintra}, and Corollaries~\ref{cor:ch16-end-to-end-ratchet}--\ref{cor:ch16-multimodal-folding-enclosure}). In particular, Corollary~\ref{cor:ch16-equal-rate-macroscopic-enclosure} routes Main Theorem~I\textup{(1)}'s phase-free $1 : 1$ equal-rate positively homogeneous $\JMk{3}$ trajectory directly to zero unseen test margin error on macroscopic $\Theta(\|\mu\|_2)$ antipodal opposing-class balls, with zero freeze ball or phase switching.

Chapter~\ref{sec:necessity-sufficiency} closes the pipeline from the opposite direction by pairing sufficiency with explicit failure witnesses whenever Data-Laplacian coherence ($D_{\mathrm{Lap}}(y) \in [0, 1]$), Jet Mother Wavelets, or active-window initialization is broken, alongside a two-phase $B = 3$ mini-batch parity-saddle breakout on $\sigma \in \JMk{k_*}^{\mathrm{qm}}(0)$ beating $\log 2$ with probability $1 - 2^{1-m}$ (Theorem~\ref{thm:init-necessity-sufficiency}).

\paragraph{Domain-independent finite-scale foundations (Book~II: Scale-Native Analysis, Chapters~\ref{sec:contagion-infinity}--\ref{sec:part5-scale-native-positioning}).}
Where Book~I completes the finite-scale theory of neural generalization up through Ratchet Enclosure, Book~II extracts the underlying algebra and geometry directly into three standalone chapters developing four universal structures over abstract commutative rings, log-tropical polytopes, and arbitrary linear ordered fields. Chapter~\ref{sec:contagion-infinity} (\emph{Cochain Calculus and Carry--Holonomy Duality}) establishes the step-$2$ Carry cochain group $T^{(2)}(M)$, its $\Sym \oplus \Skew$ cup-product split, $1$-cochain interval secants, Discrete Chen--Holonomy Duality, and singular-stratum non-commutativity of the abelianization projection $\pi_{\mathrm{GF}}$ (Theorem~\ref{thm:part5-carry-cochain-algebra}, Proposition~\ref{thm:part5-forgetful-projection-noncomm}, and Theorem~\ref{thm:part5-chen-holonomy-duality}). Chapter~\ref{sec:finite-operating-windows} (\emph{Finite Operating Polytopes}) proves that competing second-order birth ($\eta^2 T \ge c_{\mathrm{birth}}$), first-order memorization ($\varepsilon_{\mathrm{priv}}\eta T \le M_{\mathrm{mem}}$), and the Nyquist wall trap viable training inside a compact Operating Window Triangle ($\mathrm{rec}(P) = \{0\}$), classifying classical limits as wall-deleted recession rays alongside single-cutoff finite-window moduli (Theorems~\ref{thm:5-1-contagion}--\ref{thm:part5-operating-window-triangle}, Proposition~\ref{thm:part5-finite-window-separation}). Chapter~\ref{sec:part5-scale-native-positioning} (\emph{Scale-Native Analysis}) proves split-Borel $B(r, \mathbb{F})$ unipotent annihilation with rational $LDL^\top$ Positivstellensatz SOS certificates, separates the reversible rational Cayley Lorentz group $SO^+(1, 1, \mathbb{F})$ from the irreversible $(1 - s^2)$ causal cone compression semigroup over arbitrary ordered fields, isolates the $r = 1$ versus $r \ge 2$ conjugation boundary, and organizes Book~I across the three-tier algebraic stratification (Theorems~\ref{thm:part5-borel-schur-sos}--\ref{thm:part5-cone-compression-semigroup}, Proposition~\ref{prop:part5-r1-vs-r2-noncomm-boundary}).

\paragraph{The unified mechanism: escaping the curse of dimensionality through the Data Laplacian.}
Seen as a whole, the three mysteries of Chapter~\ref{sec:intro} dissolve into one principle: \emph{neural networks generalize because they escape the curse of dimensionality through the Data Laplacian}. They never bypass Euclidean volume bounds or no-free-lunch theorems. Instead, running the same Ratchet Flow across depth and time on a structured Data Laplacian~\textup{(\textbf{T1})} triggers three coupled collapses (Chapter~\ref{sec:dimensional-collapse}):
\begin{enumerate}[label=\textup{(\roman*)},leftmargin=2em,itemsep=4pt]
  \item \emph{Ambient collapse ($d \to r_{\mathrm{low}}$):} Finite-depth anisotropic contraction and $\JM$ tail silencing strip transverse nuisance variance, replacing $(R/\delta)^d$ ambient balls with dimension-free macro-valleys (Theorem~\ref{thm:ch17-cylindrical-collapse}).
  \item \emph{Hierarchical task-dimension collapse and Stage-$2$ learnability boundary:} Factoring labels along tree-like Data-DAG quotients turns the product $\prod_\ell M_\ell$ into an additive sum $\sum_\ell |S_{\ell-1}|M_\ell$ collapsing to $C$ terminal valleys (Theorem~\ref{thm:ch17-hierarchical-quotient-collapse}, with sufficient terminal sample threshold $O(C\log(C/\delta_{\mathrm{data}}))$ under hierarchical alignment in Theorem~\ref{thm:ch17-terminal-macro-valley-enclosure}). Theorem~\ref{thm:ch17-xor-tree-staircase-boundary} establishes the sharp Stage-$2$ boundary: $O(d)$-table binary XOR trees compose into global $d$-bit parity ($D_{\mathrm{Lap}} = 1$), which is exponentially hard for adaptive correlation/oracle learners, whereas staircase Data-DAGs satisfying Theorem~\ref{thm:10-4-dag}\textup{(2)}'s stagewise low-order exposure fold autonomously in polynomial samples and steps.
  \item \emph{Combinatorial search collapse ($\binom{d}{r_{\mathrm{out}}} \to$ additive spectral Ratchet):} Temporal updates extract $U_{\mathrm{task}}$ from the $t = 0$ gradient average, seal coarse modes via $(C - 1)e^{-\gamma}$ without reverse-pull, and open finer shells additively ahead of $T_{\mathrm{mem}}$ (Proposition~\ref{prop:ch17-spectral-search-collapse}).
\end{enumerate}

Neither axis suffices alone: depth without training halts at an unlearned sketch, while training without depth fails to filter transverse noise. Whenever the Data-Laplacian spectrum flattens---global parity ($D_{\mathrm{Lap}} = 1$), random labels (Gibbs risk $\ge \log C$), or pseudorandom hashes---all three collapses switch off simultaneously and memorization without transfer returns (Proposition~\ref{prop:ch17-curse-return-converse}). Uniting Book~I and Book~II thus places finite-scale neural generalization and its underlying cochain, Borel--Schur, and tropical-polytope algebra on a single deductive foundation.

%% file: chapters/ch19_conclusion/s02_what_made_the_resolution_possible.tex
\subsection{What Made the Resolution Possible}
\label{sec:conclusion-genesis}

In retrospect, the obstacle to a unified theory of neural networks was neither a shortage of technical inequalities nor a lack of empirical phenomena, but two coupled questions: \emph{how to describe a network across its singular strata}, and \emph{how finite-step learning moves upon that space}. Answering both inside one coordinate system rested on four structural commitments.

First, any finite-width network sits as a symmetry-constrained slice inside a nested Kronecker hierarchy of parameter spaces linked by unit duplication. Taking that hierarchy seriously replaced a fixed-dimensional smooth manifold with stratified singular fibers~\textup{(\textbf{M1})} and discrete-jet mother wavelets $\sigma \in \JM$~\textup{(\textbf{M2})}. Replacing global Fisher inversion $G_F^{-1}$ by active-block Schur quotients $S_{F|C}(G) = G_{FF} - G_{FC} G_{CC}^{-1} G_{CF}$ cancelled Dinh rescalings rationally and crossed $D\Phi = 0$ through exact quadratic $t^2$ birth without spectral diagonalization.

Second, a dynamical question forced an arrow of time. At initialization a network knows nothing, yet at sufficient capacity it can eventually memorize arbitrary private labels; samples whose labels can be exchanged without disturbing surrounding features must occupy nearly interchangeable local slots. Shared task structure therefore had to lock first while private memorization stayed suppressed---the genesis of \emph{coherent fitting} \cite{hamaguchi2026coherent}. In Schur coordinates, that arrow of time is a \emph{safe-denominator cascade}: Jet Carry opens new directions in the singular numerator today, and Ratchet Flow locks them positive-definite to serve safely as tomorrow's Schur denominator.

Third, two questions about coupling and domain invariance converged. Placing parameter curvature ($\theta$) and input sensitivity ($x$) inside one joint operator shifted focus from isolated diagonal blocks to the off-diagonal Cross-Hessian hinge (Chapter~\ref{sec:hinge-optimize}). Meanwhile, smoothing processes that operate seamlessly across continuous domains and discrete, compositional structures alike pointed to a coordinate-free operator: the intrinsic Data Laplacian $L_U$~\textup{(\textbf{T1})}, coupled directly to self-quenching Bregman--margin descent~\textup{(\textbf{T2})}.

Fourth, enforcing the Limit-Purge Principle (Section~\ref{sec:sna-two-principles}, Chapters~\ref{sec:contagion-infinity}--\ref{sec:finite-operating-windows}) fused those spatial and dynamical pieces by calculation rather than philosophical preference. Keeping $h > 0$, $\eta > 0$, and $m < \infty$ finite preserved nonsmooth kinks, $(1 - s^2)$ hyperbolic teeth, and two-batch holonomy, while keeping layer composition ($\ell \mapsto \ell + 1$) and parameter updates ($t \mapsto t + 1$) in the same discrete algebraic type. Spatial propagation and temporal learning thus emerged as morphisms of one correlation-immune Ratchet Flow (Part~III), yielding the three-tier algebraic stratification analyzed in Chapter~\ref{sec:part5-scale-native-positioning}.

Once that space--time keystone locked into place, the historical scaffolding dropped away. Whereas discovery ran downward---from empirical Coherent Fitting at the apex down to its harmonic, geometric, and finite-scale foundations---logical support builds strictly upward (Figure~\ref{fig:layered-modular-architecture}, Appendix~\ref{app:lean-index}). Extending the framework to a new activation family, data geometry, or architecture therefore requires checking only the interface axioms~\textup{(\textbf{M1})}--\textup{(\textbf{M2})} and~\textup{(\textbf{T1})}--\textup{(\textbf{T2})} without reproving the algebraic core. Section~\ref{sec:conclusion-open} closes by marking the five open boundaries beyond the completed trunk.

%% file: chapters/ch19_conclusion/s03_open_mathematical_problems.tex
\subsection{Scope and Boundaries}
\label{sec:conclusion-open}
\label{sec:conclusion-scope}

Every core discrete-jet, Ratchet Flow, Ratchet Enclosure, and Scale-Native Analysis theorem across Books~I--II is stated and proved directly at fixed finite scales $(m, N, L, \eta, h)$ under the Limit-Purge Principle---without continuum limits ($m, N, T \to \infty$ or $\eta, h \to 0$), hypothesis-space uniform suprema over $\Theta$, or trajectory-horizon discrete Gr\"onwall exponentials. Within Book~I (\emph{Jet Geometry and Ratchet Flow}), \textbf{Main Theorem~I} (Theorem~\ref{thm:ch15-unfrozen-euler-ratchet}) establishes phase-free $1 : 1$ equal-rate opposing-class closure from $t = 0$ on $2$-layer positively homogeneous $\JMk{3}$ cones (flowing directly to zero unseen test margin error on macroscopic $\Theta(\|\mu\|_2)$ antipodal balls via Corollary~\ref{cor:ch16-equal-rate-macroscopic-enclosure}), conditional bilateral-cone unfrozen multiclass depth-$L$ Ratchet closure after Phase-Ib readout alignment, and the sharp $(1 + \Lambda_{\mathrm{goal}})^{-2}$ discrete-curvature step boundary on bounded non-homogeneous activations; Theorem~\ref{thm:ch10-autonomous-m2-cesgd} establishes autonomous all-layer single-stencil epoch closure across general $\JMk{k}^{\mathrm{qm}}(\varepsilon_{\mathrm{dip}})$; \textbf{Main Theorem~II} (Theorem~\ref{thm:ch15-multimodal-power-folding}) proves data-blind Rademacher $2$-jet folding of $2^P$ zero-centroid multimodal pockets onto $C$ class fibers; and Theorem~\ref{thm:ch17-xor-tree-staircase-boundary} separates polynomial-time two-stage staircase Data-DAG discovery from the binary XOR-tree parity barrier. Book~II (\emph{Scale-Native Analysis}, Chapters~\ref{sec:contagion-infinity}--\ref{sec:part5-scale-native-positioning}) then establishes Carry cochains, finite operating polytopes, split-Borel--Schur invariants, and causal cone compression semigroups over abstract commutative rings and linear ordered fields. Stepping back from both books, five qualitative boundaries and three quantitative frontiers remain open beyond this volume:
\begin{enumerate}[label=\textup{(\arabic*)},leftmargin=2.2em,itemsep=2pt,topsep=3pt]
  \item \textbf{Information-theoretic unidentifiability of coherent low-frequency label bias.}
  Low data-Laplacian complexity $D_{\mathrm{Lap}} \ll 1$ separates random high-frequency label noise from structured valley tasks, not systematic mislabeling aligned with low-frequency eigenmodes of the valley Laplacian $L_W$, which remains spectrally indistinguishable from true class signal (Theorem~\ref{thm:ch18-dlap-coherence-law} and Proposition~\ref{prop:ch10-memorization-nontransfer}).

  \item \textbf{Dynamic architectures and adaptive optimizers.}
  Extending the closed space--time Ratchet trajectory to dynamic softmax attention with simultaneous quadratic $(W_Q, W_K)$ multi-head projections (beyond Theorem~\ref{thm:ch10-coupled-bonding-holonomy}'s local coupled alignment), to adaptive preconditioned optimizers such as Adam and Muon (beyond isotropic and two-timescale SGD), and to full-trajectory residual depth-ceiling bypasses beyond Proposition~\ref{prop:hinge-transport-residual}\textup{(2)} (including unattenuated constant-scale ResNets) lies outside the core plain-stack trunk.

  \item \textbf{Isotropic concentric shells and arbitrary-depth ($L \ge 3$) unknown-topology Data-DAG discovery.}
  Main Theorem~II (Theorem~\ref{thm:ch15-multimodal-power-folding}) and Theorem~\ref{thm:ch17-xor-tree-staircase-boundary}\textup{(2)} close zero-centroid $2^P \to C$ Rademacher second-jet pocket folding and two-stage staircase Data-DAG hierarchies autonomously from $t = 0$, while Theorem~\ref{thm:ch17-xor-tree-staircase-boundary}\textup{(1)} proves that unexposed $O(d)$-table binary XOR trees reduce to global $d$-bit parity. Two zero-centroid and hierarchical extensions remain open: random-bias trajectory lifting on isotropic concentric radial shells where second-moment contrast carries no low-dimensional signal subspace $U$ (beyond Proposition~\ref{prop:ch15-phase-zero-birth}'s active-shell birth), and end-to-end $t = 0$ autonomous discovery of arbitrary-depth ($L \ge 3$) Data-DAG quotients $q_L \circ \cdots \circ q_1$ of unknown graph topology under stagewise low-order exposure without assuming $\delta_{\mathrm{quot}}$.

  \item \textbf{Flat-spectrum multi-layer sparse parity.}
  Beyond the $L = 1$ monotone $\sigma \in \JMk{k_*}^{\mathrm{qm}}(0)$ parity-saddle breakout at probability $1 - 2^{1-m}$ (Theorem~\ref{thm:init-necessity-sufficiency}), closing flat-spectrum multi-layer ($L \ge 2$) zero-contrast sparse parity ($k_{\mathrm{par}} \ge 2$) remains open beyond this volume.

  \item \textbf{Explicit $k \ge 3$ discrete Carry groupoids and higher-order cascade algebras.}
  Axiom~\textup{(\textbf{M2})}, Part~II, and Book~II hold monotonicity-free across all difference orders $k \ge 2$ ($\JM = \{\JMk{k}\}_{k \ge 2}$), whereas Part~I develops explicit discrete second-jet composition identities, non-abelian Carry cochain groups, and additive multilayer collapse at order~$2$ (Theorems~\ref{thm:2-2}--\ref{thm:2-4}); explicit $k \ge 3$ discrete Carry groupoids and higher-order cross-layer cascade algebras lie outside this volume.
\end{enumerate}

Along the quantitative trunk, critical width scales quasi-linearly in depth $L$ as $m_* = O\bigl(L r_{\mathrm{task}}^2 \log(L r_{\mathrm{task}}/\delta)\bigr)$ (Theorem~\ref{thm:hinge-fa-bn}). Three concrete quantitative refinements remain open: sharpening the explicit constant prefactors in the already quasi-linear $m_*$ without concentrated initial isometry; achieving general-width ($m \ge m_*$) $1 : 1$ equal-rate unfrozen closure directly from $t = 0$ on unstructured depth-$L$ curved~\textup{(\textbf{M2})} stacks \emph{without} Phase-Ib readout pre-alignment or isotropic hidden-drift ball constraints (up to Main Theorem~I\textup{(3)}'s sharp $(1 + \Lambda_{\mathrm{goal}})^{-2}$ horizon ceiling on bounded activations, by coupling $(L - 1)$-layer multilinear gain against $e^{-M}$ Bregman quenching via sequential Borel-flag mode ignition and keeping trajectory coordinates in $k_*$-th order $\JMk{k_*}$ wavelet packets through the Abel summation bridge of Remark~\ref{rem:ch7-abel-ensemble-bridge} rather than single-neuron first-order secants); and establishing continuous Borel non-vacuity at $O(1)$ sub-valley variance radii under the global worst-case filter $M_{\mathrm{wc}}$ on general curved depth-$L$ stacks (beyond Corollary~\ref{cor:ch16-equal-rate-macroscopic-enclosure}'s $\Theta(\|\mu\|_2)$ macroscopic-ball discharge on $2$-layer positively homogeneous $\JMk{3}$ cones).

Every numbered theorem, proposition, corollary, and supporting lemma across Books~I and~II is proved in Appendix~\ref{app:proofs} and machine-verified from foundational axioms in Lean~4 \cite{demoura2021lean4} ($336$ modular files, $4{,}731$ declarations, zero \texttt{sorry}), indexed chapter-by-chapter in Appendix~\ref{app:lean-index} (Tables~\ref{tab:lean-harmonic}--\ref{tab:lean-harmonic-part4b}).

%% file: chapters/appendix_a_proofs/index.tex
\section{Complete Mathematical Proofs}
\label{app:proofs}

This appendix gives self-contained proofs for all statements in Chapters~\ref{sec:jet-algebra}--\ref{sec:part5-scale-native-positioning} and compiles the $10$ Supporting Technical Lemmas for Parts~III--IV (Section~\ref{app:supporting-lemmas}). Appendix~\ref{app:lean-index} indexes the Lean~4 formalization.

\input{chapters/appendix_a_proofs/s01_proofs_part1}
\input{chapters/appendix_a_proofs/s02_proofs_part2}
\input{chapters/appendix_a_proofs/s03a_supporting_lemmas_parts3_4}
\input{chapters/appendix_a_proofs/s03b_proofs_parts3_4}
\input{chapters/appendix_a_proofs/s03c_proofs_dimensional_collapse}
\input{chapters/appendix_a_proofs/s04_proofs_parts4_5}

%% file: chapters/appendix_a_proofs/s01_proofs_part1.tex
\subsection{Proofs for Parts~I--II (Chapters~\ref{sec:jet-algebra}--\ref{sec:data-scaling})}

\paragraph{Limit-purged formal convention.}
Treating the neural network natively in discrete Jet Geometry---via formal jets $(J_\ell, Q_\ell, C_\ell)$, dyadic $H^1$ sums, algebraic subgradients, dual secant divergences $D_W(z, \Delta) = \frac{1}{2}\Delta(\sigma(z+\Delta) - \sigma(z))$, second-order cumulants $\mathcal{D}_2(u)$, finite-difference pairings, and $0$-homogeneous projections---obeys the two core rules of the Limit-Purge Principle (Section~\ref{sec:sna-two-principles}, Chapters~\ref{sec:contagion-infinity}--\ref{sec:finite-operating-windows}): all macroscopic scaling limits ($m \to \infty$, $T \to \infty$, $N \to \infty$, $M \to \infty$) are purged, and all primary Part~I proofs below are purely algebraic via finite-$h$ Newton and divided differences. Smooth $C^{2,1}$ / line-integral / $h \to 0^+$ arguments appear strictly inside dedicated Principle~2 Remarks (never taking $h \to 0$ across nonsmooth $\JMk{3}$ kinks or $\eta \to 0$ on discrete SGD steps).

\subsubsection{Chapter~\ref{sec:jet-algebra}}
\label{app:jet-algebra}

\paragraph{Proof of Theorem~\ref{thm:2-1}.}
Set $a := g(x)$, $\Delta_u := \delta_u g(x) = g(x+u) - g(x)$, and $\Delta_v := \delta_v g(x) = g(x+v) - g(x)$, so $\tilde{y}_{11} = a + \Delta_u + \Delta_v$ and $g(x+u+v) - \tilde{y}_{11} = \delta^2_{u,v} g(x)$. Adding and subtracting $f(\tilde{y}_{11})$ yields
\begin{align*}
\delta^2_{u,v}(f \circ g)(x)
&= f(g(x+u+v)) - f(g(x+u)) - f(g(x+v)) + f(g(x)) \\
&= \bigl[f(a + \Delta_u + \Delta_v) - f(a + \Delta_u) - f(a + \Delta_v) + f(a)\bigr] + \bigl[f(g(x+u+v)) - f(\tilde{y}_{11})\bigr] \\
&= \bigl(\delta^2_{\delta_u g(x),\, \delta_v g(x)} f\bigr)(g(x)) + S_f(\tilde{y}_{11}, g(x+u+v))\bigl(\delta^2_{u,v} g(x)\bigr).
\end{align*}
No regularity of $f$ or $g$ is used. \hfill$\blacksquare$

\paragraph{Proof of Theorem~\ref{thm:2-2}.}
For (1), both $((J_3, Q_3) \circ_2 (J_2, Q_2)) \circ_2 (J_1, Q_1)$ and $(J_3, Q_3) \circ_2 ((J_2, Q_2) \circ_2 (J_1, Q_1))$ have first component $J_3 \circ J_2 \circ J_1$; linearity of $J_3$ equates both second components:
\begin{align}
&\bigl(Q_3(J_2 \cdot, J_2 \cdot) + J_3 \circ Q_2\bigr)(J_1 u, J_1 v) + (J_3 \circ J_2)(Q_1(u, v)) \nonumber\\
&\quad= Q_3(J_2 J_1 u, J_2 J_1 v) + J_3\bigl(Q_2(J_1 u, J_1 v) + J_2(Q_1(u, v))\bigr).
\end{align}
Clearly $(\mathrm{id}, 0)$ is the two-sided identity, and for invertible $J$, $(J, Q)^{-1} := (J^{-1},\, (u,v) \mapsto -J^{-1}Q(J^{-1} u, J^{-1} v))$ satisfies $(J, Q)^{-1} \circ_2 (J, Q) = (J^{-1}J,\, -J^{-1}Q(J^{-1}J\cdot, J^{-1}J\cdot) + J^{-1}Q) = (\mathrm{id}, 0)$ and similarly $(J, Q) \circ_2 (J, Q)^{-1} = (\mathrm{id}, 0)$. Whenever $\dim V \ge 1$, picking any nonzero $v \in V$ and a linear functional $\varphi \in V^*$ with $\varphi(v) = 1$, the elements $g_1 := (2\,\mathrm{id}_V, 0)$ and $g_2 := (\mathrm{id}_V, Q)$ with symmetric bilinear $Q(x, y) := \varphi(x)\varphi(y)\,v$ lie in $G^2(V)$ yet satisfy $(g_1 \circ_2 g_2)_Q(v, v) = 2v \neq 4v = (g_2 \circ_2 g_1)_Q(v, v)$, so $G^2(V)$ is non-abelian.

For (2), induct on $L \ge 1$. At $L = 1$, $P_{1,2} = P_{0,1} = \mathrm{id}$ reduces \eqref{eq:depth-L-collapse} to $Q_1(u, v)$. Composing left with $(J_{L+1}, Q_{L+1})$ via linearity of $J_{L+1}$ and $J_{L+1} \circ P_{L, \ell+1} = P_{L+1, \ell+1}$ gives
\begin{align}
Q_{L+1:1}(u, v)
&= Q_{L+1}(P_{L, 1} u, P_{L, 1} v) + J_{L+1}\!\left(\sum_{\ell=1}^{L} P_{L, \ell+1}\bigl(Q_\ell(P_{\ell-1, 1} u, P_{\ell-1, 1} v)\bigr)\right) \nonumber\\
&= P_{L+1, L+2}\bigl(Q_{L+1}(P_{L, 1} u, P_{L, 1} v)\bigr) + \sum_{\ell=1}^{L} P_{L+1, \ell+1}\bigl(Q_\ell(P_{\ell-1, 1} u, P_{\ell-1, 1} v)\bigr).
\end{align}
For (3), if $u \in \ker P_{\ell-1, 1}$, then for every $m \ge \ell$ we have $P_{m-1, 1} u = P_{m-1, \ell}(P_{\ell-1, 1} u) = 0$ (with $P_{\ell-1, \ell} = \mathrm{id}$ at $m = \ell$), so bilinearity of $Q_m$ and linearity of $P_{L, m+1}$ extinguish every channel $m \ge \ell$ in~\eqref{eq:depth-L-collapse}. Applying the same identity with $\ell$ replaced by $\ell + 1$, if $u \in \ker P_{\ell, 1}$ then $P_{m-1, 1} u = P_{m-1, \ell+1}(P_{\ell, 1} u) = 0$ for every strictly higher channel $m > \ell$ (with $P_{\ell, \ell+1} = \mathrm{id}$ at $m = \ell + 1$, and vacuously when $\ell = L$), extinguishing all $m > \ell$ while leaving the $m = \ell$ channel $P_{L, \ell+1}\bigl(Q_\ell(P_{\ell-1, 1} u, P_{\ell-1, 1} v)\bigr)$ (and in particular $P_{\ell-1, 1} u$) unrestricted. If $\im Q_m \subseteq \ker P_{L, m+1}$ for all $m < \ell$, then $P_{L, m+1}\bigl(Q_m(P_{m-1, 1} u, P_{m-1, 1} v)\bigr) = 0$ for every $m < \ell$ (vacuously when $\ell = 1$). Combining $u \in \ker P_{\ell, 1}$ with $\im Q_m \subseteq \ker P_{L, m+1}$ for all $m < \ell$---or assuming $Q_m = 0$ for all $m \neq \ell$---leaves only the single summand $Q_{L:1}(u, v) = P_{L, \ell+1}\bigl(Q_\ell(P_{\ell-1, 1} u, P_{\ell-1, 1} v)\bigr)$ in~\eqref{eq:depth-L-collapse}. \hfill$\blacksquare$

\paragraph{Proof of Theorem~\ref{thm:2-3}.}
For (1), both $((a,A)\star(b,B))\star(c,C)$ and $(a,A)\star((b,B)\star(c,C))$ equal $(a+b+c,\, A+B+C + ab^\top + ac^\top + bc^\top)$; $(0,0)$ is the identity, and $(a,A)\star(-a,-A+aa^\top) = (0,0)$ on both sides. For $d \ge 2$, the standard basis vectors $e_1, e_2 \in \mathbb{R}^d$ satisfy $(e_1, 0) \star (e_2, 0) = (e_1 + e_2, e_1 e_2^\top) \neq (e_1 + e_2, e_2 e_1^\top) = (e_2, 0) \star (e_1, 0)$, witnessing non-commutativity. For (2),
\begin{align*}
(a, A) \star (b, B) &= (a + b,\, A + B + a b^\top), \\
(a, A)^{-1} \star (b, B)^{-1} &= (-a, -A + a a^\top) \star (-b, -B + b b^\top) = (-a - b,\, -A - B + a a^\top + b b^\top + a b^\top),
\end{align*}
and multiplying gives $[(a, A), (b, B)]_\star = (0,\, a a^\top + b b^\top + 2 a b^\top - (a + b)(a + b)^\top) = (0,\, a b^\top - b a^\top) = (0,\, 2\,\Skew(a b^\top))$. For (3), $(+\delta) + (-\delta) = 0$, $(\delta, 0)\star(-\delta, 0) = (0, -\delta\delta^\top)$, and for the canonical lift $\mathbf{j}_2(\pm\delta) = (\pm\delta, \tfrac{1}{2}\delta\delta^\top)$ one has $\mathbf{j}_2(+\delta)\star\mathbf{j}_2(-\delta) = (0,\, \tfrac{1}{2}\delta\delta^\top + \tfrac{1}{2}\delta\delta^\top - \delta\delta^\top) = (0, 0)$, whereas componentwise summation yields $\mathbf{j}_2(+\delta) + \mathbf{j}_2(-\delta) = (0, +\delta\delta^\top)$ and $(+\delta)(+\delta)^\top + (-\delta)(-\delta)^\top = 2\delta\delta^\top = 2\,\Sym(\delta\delta^\top)$. For (4), symmetric $S$ and skew $K$ obey $\langle S, K \rangle_F = \tr(S K) = \tr(K^\top S^\top) = -\tr(K S) = -\tr(S K) = 0$, so $\|a b^\top\|_F^2 = \|\Sym(a b^\top)\|_F^2 + \|\Skew(a b^\top)\|_F^2$. \hfill$\blacksquare$

\paragraph{Proof of Theorem~\ref{thm:2-4} and Corollary~\ref{cor:2-4-finite-h-rank-jump}.}
From $(D\tilde{\Phi}, D^2\tilde{\Phi}) = (D\Phi, D^2\Phi) \circ_2 (J_\psi, Q_\psi)$, we have $D\tilde{\Phi}\,\tilde{u} = D\Phi(J_\psi \tilde{u})$ and $D^2\tilde{\Phi}(\tilde{u}, \tilde{v}) = D^2\Phi(J_\psi \tilde{u}, J_\psi \tilde{v}) + D\Phi(Q_\psi(\tilde{u}, \tilde{v}))$. Thus $\tilde{H}_A(\tilde{u}, \tilde{v}) =\allowbreak D^2\ell(D\Phi(J_\psi \tilde{u}),\allowbreak D\Phi(J_\psi \tilde{v})) =\allowbreak H_A(J_\psi \tilde{u}, J_\psi \tilde{v})$, and bilinearity kills $H_A(u, v)$ whenever $D\Phi\,u = 0$ or $D\Phi\,v = 0$, giving (1). By linearity of $D\ell$,
\begin{equation}
\tilde{H}_B(\tilde{u}, \tilde{v}) = D\ell\bigl(D^2\Phi(J_\psi \tilde{u}, J_\psi \tilde{v})\bigr) + D\ell\bigl(D\Phi(Q_\psi(\tilde{u}, \tilde{v}))\bigr) = H_B(J_\psi \tilde{u}, J_\psi \tilde{v}) + D_\theta L\bigl(Q_\psi(\tilde{u}, \tilde{v})\bigr),
\end{equation}
giving (2). At $D_\theta L = 0$ the remainder vanishes, and $\pi_{C_1}(\im D\Phi) = 0$ gives $\pi_{C_1}(D^2\tilde{\Phi}(\tilde{u}, \tilde{v})) = \pi_{C_1}(D^2\Phi(J_\psi \tilde{u}, J_\psi \tilde{v}))$ unconditionally, giving (3). For (4), $H_L(u, u) = H_A(u, u) + H_B(u, u)$ equals $H_B(u, u) < 0$ on $u \in \ker D\Phi$, where $D_\theta L = 0$ kills $D\ell$ on $I_1$; hence $H_B(u, u) = D\ell(D^2\Phi(u, u)) < 0$ forces $D^2\Phi(u, u) \notin I_1$, i.e., $\mathrm{II}_{\mathrm{sing}}(u, u) \neq 0$ purely algebraically. For Corollary~\ref{cor:2-4-finite-h-rank-jump}, on finite-dimensional spaces $E = \Theta$ with $B_0 = D^2\ell \succ 0$, arbitrary $\theta_0, u \in E$, fixed $h > 0$ and $t \neq 0$, centered finite-stencil $J_h$ of Definition~\ref{def:discrete-rank-birth}\textup{(2)} (or forward $J_h^{+,\mathcal{B}}$ per Remark~\ref{rem:ch4-relu-open-cone}), direct-sum split $E = W_0 \oplus K_1^{(h)}$ ($J_h(\theta_0)|_{W_0}$ coercive), $V_2 \subseteq K_1^{(h)}$ ($r_2 = \dim V_2 \ge 1$, so $\varepsilon_0 = 0$), uniform two-sided outer curvature bound $\lambda_B B_0 \preceq B(\theta_0 + tu) \preceq \Lambda_B B_0$ ($0 < \lambda_B \le \Lambda_B < \infty$), and $\alpha_\parallel, \alpha_\perp, \beta_V \ge 0$, $\kappa_{\mathrm{birth}} > 0$ obeying~\eqref{eq:discrete-birth-margin}, Theorem~\ref{thm:3-1c-discrete-multidim-birth}\textup{(2)} directly yields $\operatorname{rank} g_{A,h}(\theta_0 + tu) \ge \operatorname{rank} g_{A,h}(\theta_0) + r_2$ with respect to the fixed basis $\mathcal{B}$, with zero $C^{2,1}$ hypothesis. For (5), whenever $D\Phi\,u \neq 0$ and $D^2\ell \succ 0$ on $\im D\Phi$, we have $H_A(u, u) = D^2\ell(D\Phi\,u, D\Phi\,u) > 0$; thus $H_B(u, u) > -H_A(u, u)$ implies $H_L(u, u) > 0$, specializing under the pointwise hypothesis $H_B(u, u) = 0$ at $(\theta, u)$ to $H_L(u, u) = H_A(u, u) > 0$. \hfill$\blacksquare$

\begin{remark}[Principle~2 smooth-slice $C^{2,1}$ envelope for Corollary~\ref{cor:2-4-finite-h-rank-jump}]
When $\Phi$ is locally $C^{2,1}$ on an open ball $B(\theta_0, \rho)$ ($\rho > 0$) with $\|D^2\Phi_\theta - D^2\Phi_{\theta_0}\|_{\mathrm{op}} \le L_2'\|\theta - \theta_0\|$ and $M_D := \|D^2\Phi_0\|_{\mathrm{op}} + L_2'\rho$, setting $\delta_R := \rho/(\|u\| + 1) > 0$ and integrating $D\Phi_{\theta_0+tu}(z) - D\Phi_0(z) = \int_0^t D^2\Phi_{\theta_0+su}(u, z)\,ds$ yields $\|D\Phi_{\theta_0+tu}(w) - D\Phi_0(w)\| \le M_D\|u\||t|\|w\|$ on $W_0$ and $\|D\Phi_{\theta_0+tu}(v) - t D^2\Phi_0(u, v)\| = \|\int_0^t (D^2\Phi_{\theta_0+su} - D^2\Phi_0)(u, v)\,ds\| \le \frac{1}{2}L_2'\|u\|^2 t^2\|v\|$ on $K_1$ (since $D\Phi_0 v = 0$), giving the smooth remainder envelope $\|D\Phi_{\theta_0+tu}(w+v) - (D\Phi_0 w + t D^2\Phi_0(u, v))\| \le M_1|t|\|w\| + M_2 t^2\|v\|$ on $|t| < \delta_R$ with $M_1 := M_D\|u\|$ and $M_2 := \frac{1}{2}L_2'\|u\|^2$. Equipping finite-dimensional $F$ with the $D^2\ell$-norm (with $D^2\ell$-orthogonal projection $P_{\perp,D^2\ell}$ onto $I_1^{\perp_{D^2\ell}}$, $P_{\perp,D^2\ell}|_{I_1} = 0$, $\|P_{\perp,D^2\ell}\|_{\mathrm{op},D^2\ell} \le 1$) and choosing complements $W_0$ of $K_1$ (dimension $r_1 := \dim W_0$) and $V_2 \subseteq K_1$ of $\ker\mathrm{II}_u$ ($r_2 := \dim V_2 = r_2(u) \ge 1$ since $\mathrm{II}_{\mathrm{sing}}(u, u) \neq 0$). For any injective linear map $T : V \to F$ on a finite-dimensional subspace $V$ of dimension $r \ge 1$ with basis $(b_1, \dots, b_r)$ and positive-definite $D^2\ell$-Gram matrix $M_{ij} := \langle T b_i, T b_j\rangle_{D^2\ell} \succ 0$, sequential Schur ($LDL^\top$) factorization gives the explicit closed-form rational lower bound $M \succeq \frac{\det M}{(\operatorname{tr} M)^{r-1}} I_r$ (equality at $r = 1$; for $r \ge 2$ and any $\xi \in \mathbb{R}^r \setminus \{0\}$, extending $\xi$ by unnormalized Gram--Schmidt to $P = [\xi, U]$ with pairwise orthogonal nonzero columns ($\xi$ and $U = [u_2, \dots, u_r]$) and $D := U^\top M U \succ 0$ yields $\frac{\xi^\top M\xi}{\|\xi\|_2^2} \ge \frac{\det(P^\top M P)}{\|\xi\|_2^2 \det D} = \frac{\det M \prod_{j=2}^r \|u_j\|_2^2}{\det D} \ge \frac{\det M}{(\operatorname{tr} M)^{r-1}}$, using $LDL^\top$ diagonal dominance $\det D \le \prod_{j=2}^r (u_j^\top M u_j)$ and $u^\top M u \le \|M\|_F\|u\|_2^2 \le (\operatorname{tr} M)\|u\|_2^2$ since $M_{ab}^2 \le M_{aa} M_{bb}$). Applying this to the Gram matrix $G_0 \succ 0$ of $D\Phi_0|_{W_0}$ in a basis $(b_1, \dots, b_{r_1})$ of $W_0$ (when $r_1 \ge 1$) and the Gram matrix $G_2 \succ 0$ of $P_{\perp,D^2\ell} D^2\Phi_0(u, \cdot)|_{V_2}$ in a basis $(v_1, \dots, v_{r_2})$ of $V_2$ (injective since $P_{\perp,D^2\ell} z = 0 \iff z \in I_1$ and $V_2 \cap \ker\mathrm{II}_u = \{0\}$) yields explicit constants $c_0^2 := \frac{\det G_0}{(\operatorname{tr} G_0)^{r_1-1} C_0} > 0$ (or $c_0 := 1$ if $W_0 = \{0\}$) and $c_2^2 := \frac{\det G_2}{(\operatorname{tr} G_2)^{r_2-1} C_2} > 0$ (with $C_0 = C_2 = 1$ in an orthonormal basis for $\|\cdot\|$, or $C_0 := \sum_{i=1}^{r_1}\|b_i\|^2$, $C_2 := \sum_{j=1}^{r_2}\|v_j\|^2$ in an arbitrary basis since $\|x\|^2 \le C\|\xi\|_2^2$ by Cauchy--Schwarz)---giving $c_0^2, c_2^2 > 0$ in four field operations with zero unit-sphere compactness---so $\|D\Phi_0 w\| \ge c_0\|w\|$ on $W_0$, $\|P_{\perp,D^2\ell} D^2\Phi_0(u, v)\| \ge c_2\|v\|$ on $V_2$, and $\|D^2\Phi_0(u, v)\| \le L_2\|v\|$ on $V_2$ with $L_2 := \|D^2\Phi_0(u, \cdot)\|_{\mathrm{op}}$ (in the $D^2\ell$-norm). With these constants, set $A := L_2 + M_2 + 1$, $t_1 := \min(1, \frac{c_0}{2(M_1+1)}, \frac{c_2}{2(M_2+1)})$, and $t_{\mathrm{birth}} := \min(\delta_R, t_1, \frac{c_0 c_2}{4(4 M_1 A + 1)}) > 0$. For $0 < |t| < t_{\mathrm{birth}}$ and nonzero $w + v \in W_0 \oplus V_2$, $\|D\Phi_{\theta_0+tu}(w+v)\| \ge \max\bigl(\frac{c_2}{2}|t|\|v\| - M_1|t|\|w\|,\, \frac{c_0}{2}\|w\| - A|t|\|v\|\bigr)$, yielding $\ge \frac{c_0}{4}\|w\| > 0$ when $\|w\| \ge \frac{4A}{c_0}|t|\|v\|$ and $\ge (\frac{c_2}{2} - \frac{4 M_1 A}{c_0}|t|)|t|\|v\| > \frac{c_2}{4}|t|\|v\| > 0$ otherwise; shrinking $t_{\mathrm{birth}} > 0$ by continuity of $\theta \mapsto D^2\ell_{\Phi(\theta)}$ so $D^2\ell_{\Phi(\theta_0+tu)} \succ 0$ recovers $\operatorname{rank} D\Phi_{\theta_0+tu} = \operatorname{rank} g_A(\theta_0+tu) \ge \operatorname{rank} g_A(\theta_0) + r_2(u) > \operatorname{rank} D\Phi_0$.
\end{remark}

\subsubsection{Chapter~\ref{sec:singular-filtration}}

\paragraph{Proof of Theorem~\ref{thm:filtration-tb} and Proposition~\ref{prop:filtration-finite-scale-gauge}.}
For (1), restricting $\forall w \in E$ to $\forall u \in K_1$ gives $K_2^{\mathrm{str}} \subseteq K_2 \subseteq K_1 \subseteq E$. Under $\Phi' = \Phi \circ \psi$ with $(J_\psi \in \mathrm{GL}(E), Q_\psi, C_\psi)$, $D\Phi' = D\Phi_0 J_\psi$ and $D^2\Phi'(u, v) = D^2\Phi_0(J_\psi u, J_\psi v) + D\Phi_0(Q_\psi(u, v))$; $\pi_{C_1} : F \to F/I_1$ kills $D\Phi_0(Q_\psi(u, v)) \in I_1$, leaving $\pi_{C_1}(D^2\Phi'(u, v)) = \pi_{C_1}(D^2\Phi_0(J_\psi u, J_\psi v))$. On $u, v, w \in K_2^{\mathrm{str}}(\Phi')$, $J_\psi u, J_\psi v, J_\psi w \in K_2^{\mathrm{str}}(\Phi)$ places all three $D^2\Phi_0(Q_\psi(\cdot,\cdot), J_\psi\cdot)$ cross-terms and $D\Phi_0(C_\psi(u,v,w))$ inside $I_1$, so $\pi_{C_1}$ kills all four remainder terms independently of $Q_\psi, C_\psi$.

For (2), bijectivity of $J_\psi$ gives $\im D\Phi' = I_1$, $K_1(\Phi') = J_\psi^{-1} K_1(\Phi)$, $K_2(\Phi') = J_\psi^{-1} K_2(\Phi)$, $K_2^{\mathrm{str}}(\Phi') = J_\psi^{-1} K_2^{\mathrm{str}}(\Phi)$, and $\mathrm{II}_u^{\Phi'}(K_1(\Phi')) = \mathrm{II}_{J_\psi u}^\Phi(K_1(\Phi))$, so $r_2^{\Phi'}(u) = r_2^\Phi(J_\psi u)$. Under $(J_\chi \in \mathrm{GL}(F), Q_\chi, C_\chi)$, $(u, v) \in E \times K_1(\Phi')$ has $D\Phi' v = 0$, so $D^2(\chi \circ \Phi')(u, v) = J_\chi D^2\Phi'(u, v) \equiv J_\chi D^2\Phi_0(J_\psi u, J_\psi v) \pmod{\im(J_\chi D\Phi_0)}$; on $(K_2^{\mathrm{str}}(\Phi'))^3$, $D\Phi' = 0$ eliminates all $Q_\chi, C_\chi$ terms, leaving $J_\chi D^3\Phi_0(J_\psi\cdot)$ modulo $\im(J_\chi D\Phi_0)$.

For (3), if $w \mapsto \mathrm{II}_w \in \mathrm{Hom}(K_1, C_1)$ is surjective and $c_0 \in C_1 \setminus \{0\}$, any $v \in K_2^{\mathrm{str}} \setminus \{0\}$ extends to $\alpha : K_1 \to C_1$ with $\alpha(v) = c_0$; picking $w \in E$ with $\mathrm{II}_w = \alpha$ gives $\pi_{C_1}(D^2\Phi_0(w, v)) = c_0 \neq 0$, contradiction, so $K_2^{\mathrm{str}} = \{0\}$. Complementarily, on the formal $3$-jet $(J_0, Q_0, C_0)$, if $J_0 v_0 = 0$ and $Q_0(w, v_0) = -J_0(A_0 w)$ for all $w \in E$, then $v_0 \in K_1$ and $Q_0(w, v_0) = J_0(-A_0 w) \in I_1$ for every $w \in E$, placing $v_0 \in K_2^{\mathrm{str}}$ purely algebraically. For Proposition~\ref{prop:filtration-finite-scale-gauge}, at finite scales $s \neq 0$ and $h > 0$, given $\Phi(\theta + s g_s(\theta)) = \Phi(\theta)$ with $v_0 := g_s(\theta_0)$, $A_{s,h}(w) := h^{-1}\bigl(g_s(\theta_0 + hw) - g_s(\theta_0)\bigr)$, and $d := \theta_0 + hw + s v_0$, evaluating at $\theta_0$ gives $D_s^+\Phi(\theta_0)[v_0] = s^{-1}(\Phi(\theta_0 + s g_s(\theta_0)) - \Phi(\theta_0)) = 0$, while substituting $\Phi(\theta_0 + s v_0) = \Phi(\theta_0)$ and $\Phi(\theta_0 + hw) = \Phi\bigl(\theta_0 + hw + s g_s(\theta_0 + hw)\bigr) = \Phi\bigl(d + sh A_{s,h}(w)\bigr)$ into $\delta^2_{hw, s v_0}\Phi(\theta_0)$ yields
\[
  \frac{1}{sh}\,\delta^2_{hw,\, s v_0}\Phi(\theta_0)
  \;=\; \frac{\Phi(d) - \Phi\bigl(d + sh A_{s,h}(w)\bigr)}{sh}
  \;=\; -D_{sh}^+\Phi(d)[A_{s,h}(w)],
\]
establishing~\eqref{eq:finite-scale-gauge} identically. This lies in $I_1$ \emph{whenever} $D_{sh}^+\Phi(d)[A_{s,h}(w)] \in I_1$ (e.g., constant tangent image across $d$, or in the $s, h \to 0$ smooth-slice limit), and is not claimed unconditionally in $I_1$ at fixed $(s, h)$. \hfill$\blacksquare$

\begin{remark}[Principle~2 smooth-slice proof for Remark~\ref{rem:gauge-smooth-slice}]
For jointly $C^2$ $\Phi(\psi_\alpha(\theta)) = \Phi(\theta)$ with $\psi_0 = \mathrm{id}$, differentiating in $\alpha$ at $0$ gives $D\Phi_\theta(\partial_\alpha\psi_\alpha(\theta)|_0) = 0$ on a neighborhood $U$ of $\theta_0$, hence $D\Phi_0 v_0 = 0$ ($v_0 := \partial_\alpha\psi_\alpha(\theta_0)|_0 \in K_1$). Differentiating in $\theta$ along $w \in E$ at $\theta_0$ and applying symmetry of mixed partials yields $D^2\Phi_0(w, v_0) + D\Phi_0(A_0 w) = 0$ ($A_0 := \partial_\alpha D\psi_\alpha(\theta_0)|_0$), which satisfies the algebraic premise of Theorem~\ref{thm:filtration-tb}\textup{(3)} and gives $v_0 \in K_2^{\mathrm{str}}$.
\end{remark}

\subsubsection{Section~\ref{sec:coupling} (Chapter~\ref{sec:singular-filtration})}
\label{app:coupling}

\paragraph{Proof of Theorem~\ref{thm:3-2-coupling} and softmax skewness / Bregman monotonicity.}
For (1), symmetry and bilinearity of $B$ give
\begin{align*}
  g_A(s) - g_A(0)
  &\;=\; \bigl(c(s) - c(0)\bigr)B\bigl(\varphi(0), \varphi(0)\bigr) + c(s)\,B\bigl(\varphi(s) - \varphi(0),\, \varphi(s) + \varphi(0)\bigr);
\end{align*}
dividing by $s \neq 0$ yields $\Delta_s^+ g_A = (\Delta_s^+ c)B(\varphi(0), \varphi(0)) + 2c(s)\,B(q_s, \varphi_{\mathrm{mid}}(s))$, establishing~\eqref{eq:discrete-metric-evolution}. Parts~(2)--(3) follow immediately (when $\Delta_s^+ c = 0$, $c(s) > 0$, $s > 0$, $g_A(s) < g_A(0) \iff \Delta_s^+ g_A < 0 \iff B(q_s, \varphi_{\mathrm{mid}}(s)) < 0$; when $q_s = 0$ and $\Delta_s^+ c = 0$, $\Delta_s^+ g_A = 0$ so $g_A(s) = g_A(0)$). For (4) (Principle~2 smooth-slice limit), when $B$ is continuous and $c, \varphi$ are differentiable at $0$, letting $s \to 0$ gives $\Delta_s^+ c \to c'(0)$, $c(s) \to c(0)$, $q_s \to \varphi'(0) = D^2\Phi_\theta(u, w)$, and $\varphi_{\mathrm{mid}}(s) \to \varphi(0) = D\Phi_\theta u$, recovering~\eqref{eq:metric-evolution}.

For softmax cross-entropy $\ell_{\mathrm{CE}}(z) = \log(\sum_c e^{z_c}) - z_y$ with $p = \mathrm{softmax}(z)$, $q := 1 - p_y \in (0, \frac{1}{2})$, $v := D\Phi_\theta w$ satisfying $\bar{d} := v_y - \max_{c \neq y} v_c > 0$, and $Z_c := v_y - v_c$ ($Z_y = 0$, $Z_c \ge \bar{d} > 0$ for $c \neq y$), denote conditional expectation over $c \neq y$ under $\tilde{p}_c := p_c / q$ by $\mathbb{E}[\cdot]$ and set $m_1 := \mathbb{E}[Z] \ge \bar{d}$ and $m_2 := \mathbb{E}[Z^2] \ge m_1^2$. Since $\mathbb{E}_p[Z] = q m_1$ and $v_c - \mathbb{E}_p[v] = -(Z_c - q m_1)$, expanding $(Z - q m_1)^3 = \bigl((Z - m_1) + p_y m_1\bigr)^3$ gives
\begin{align*}
  T_{\mathrm{Amari}}(v, v, v)
  &\;=\; -\mathbb{E}_p\bigl[(Z - q m_1)^3\bigr] \\
  &\;=\; -q\Bigl[\mathbb{E}\bigl[(Z - m_1)^3\bigr] + 3 p_y m_1(m_2 - m_1^2) + p_y(1 - 2q)m_1^3\Bigr] \\
  &\;=\; -q\Bigl[\mathbb{E}\bigl[(Z - m_1)^2(Z + \tfrac{1}{2}m_1)\bigr] \\
  &\qquad\quad + \bigl(\tfrac{1}{2} - q\bigr)m_1\bigl(3 m_2 - (1 + 2q)m_1^2\bigr)\Bigr] \\
  &\;\le\; -q\bigl(\tfrac{1}{2} - q\bigr)m_1(2 - 2q)m_1^2
  \;=\; -p_y(1 - p_y)(2p_y - 1)m_1^3 \\
  &\;\le\; -p_y(1 - p_y)(2p_y - 1)\bar{d}^3 \;<\; 0.
\end{align*}
For finite-step Bregman monotonicity at any $s > 0$, set $\mu_0 := \mathbb{E}_p[Z] = q m_1$ and $V_0 := D^2\ell_{\mathrm{CE}}(z)[v, v] = \mathrm{Var}_p(Z) = q m_2 - q^2 m_1^2$. Since $q < \frac{1}{2}$ and $m_2 \ge m_1^2 \ge \bar{d}^2$, $V_0 - \mu_0^2 = q m_2 - 2q^2 m_1^2 \ge q(1 - 2q)m_1^2 \ge (1 - p_y)(2p_y - 1)\bar{d}^2 > 0$, so $0 < \mu_0 < \sqrt{V_0}$ and $z_+ := \mu_0 + \sqrt{V_0} > 0$. Writing $p' := \mathrm{softmax}(z + sv)$, $w_c := e^{-s Z_c} \in (0, 1)$ ($c \neq y$, $w_y = 1$), $Z_{\mathrm{norm}} := p_y + \sum_{c \neq y} p_c w_c > 0$, $g(u) := (u - \mu_0)^2 - V_0$, and $w_+ := e^{-s z_+} \in (0, 1)$, we have $g(Z_c) < 0$ with $w_c > w_+$ whenever $Z_c \in (0, z_+)$, and $g(Z_c) \ge 0$ with $w_c \le w_+$ whenever $Z_c \ge z_+$; hence $(w_c - w_+)g(Z_c) \le 0$ for every $c \neq y$. Using $p_y g(0) + \sum_{c \neq y} p_c g(Z_c) = \mathrm{Var}_p(Z) - V_0 = 0$, $g(0) = \mu_0^2 - V_0 < 0$, and $\mathrm{Var}_{p'}(Z) \le \mathbb{E}_{p'}[(Z - \mu_0)^2]$ yields (with zero derivatives or path integration)
\[
  \begin{aligned}
    D^2\ell_{\mathrm{CE}}(z + sv)[v, v] - V_0
    &\;\le\; \frac{p_y g(0) + \sum_{c \neq y} p_c w_c g(Z_c)}{Z_{\mathrm{norm}}} \\
    &\;\le\; \frac{(1 - w_+)\,p_y(\mu_0^2 - V_0)}{Z_{\mathrm{norm}}} \\
    &\;\le\; -\frac{1 - e^{-s(\mu_0 + \sqrt{V_0})}}{Z_{\mathrm{norm}}}\,p_y(1 - p_y)(2p_y - 1)\bar{d}^2
    \;<\; 0,
  \end{aligned}
\]
so $\Delta_s^+ D^2\ell_{\mathrm{CE}}(z)[v, v] < 0$ for every finite $s > 0$. \hfill$\blacksquare$

\paragraph{Proof of Proposition~\ref{prop:3-1a-discrete-awakening-schur}.}
For~\textup{(1)--(2)}, expanding $\delta^2_{tu, hv}\Phi(\theta_0) + \delta^2_{tu, hv}\Phi(\theta_0 - hv)$ cancels $\Phi(\theta_0 + tu)$ and $\Phi(\theta_0)$, leaving $\Phi(\theta_0 + tu + hv) - \Phi(\theta_0 + tu - hv) - \Phi(\theta_0 + hv) + \Phi(\theta_0 - hv) = \delta^2_{tu, 2hv}\Phi(\theta_0 - hv) = 2h(D_h\Phi(\theta_0+tu)[v] - D_h\Phi(\theta_0)[v]) = 2th\,\mathcal{Q}_{t,h}(u,v)$. Thus~\eqref{eq:discrete-secant-awakening} holds identically with zero regularity; linearly extending along $\mathcal{B}$ yields the exact operator identity $J_h(\theta_0 + t u) = J_h(\theta_0) + t\,\mathcal{Q}_{t,h}(u)$ (using only $t \neq 0$; entrywise $t(th)^{-1} = h^{-1}$ on forward stencils $J_h^+$, and by definition of $\mathcal{Q}_{t,h}$ on centered stencils $J_h$), and right-multiplying by any $V_B$ with $J_h(\theta_0) V_B = 0$ gives $J_h(\theta_0 + t u) V_B = t\,\mathcal{Q}_{t,h}(u) V_B$. When $\|D_h\Phi(\theta_0)[v]\|_{B_0} \le \varepsilon_{\mathrm{dir}}$, the triangle inequality gives $(|t|\|\mathcal{Q}_{t,h}(u,v)\|_{B_0} - \varepsilon_{\mathrm{dir}})_+ \le \|D_h\Phi(\theta_0+tu)[v]\|_{B_0} \le |t|\|\mathcal{Q}_{t,h}(u,v)\|_{B_0} + \varepsilon_{\mathrm{dir}}$; squaring and applying $\lambda_B B_0 \preceq B(\theta_0+tu) \preceq \Lambda_B B_0$ yields the directional birth bounds (exact equality when $\varepsilon_{\mathrm{dir}} = 0$).

For~\textup{(3)}, substitute $\mathcal{Q}_{t,h}(u) v = J_h(\theta_0) w_{\star,t,h}(v) + q_{\perp,t,h}(v)$. Since $q_{\perp,t,h}(v) \in (I_1^{(h)})^{\perp_{B_0}}$, $B_0$-orthogonality yields
\[
  \bigl\|J_h(\theta_0) w + t\,\mathcal{Q}_{t,h}(u) v\bigr\|_{B_0}^2
  \;=\; \bigl\|J_h(\theta_0)\bigl(w + t\,w_{\star,t,h}(v)\bigr)\bigr\|_{B_0}^2 + t^2\|q_{\perp,t,h}(v)\|_{B_0}^2,
\]
whose unique minimum over $W_0$ (by injectivity of $J_h(\theta_0)|_{W_0}$ and $B_0 \succ 0$) occurs at $w = -t\,w_{\star,t,h}(v)$ and equals $t^2\|q_{\perp,t,h}(v)\|_{B_0}^2 = t^2\|\pi_{C_1^{(h)}}(\mathcal{Q}_{t,h}(u)v)\|_{B_0}^2$. \hfill$\blacksquare$

\paragraph{Proof of Theorem~\ref{thm:3-1c-discrete-multidim-birth}.}
For~\textup{(1)}, note first that $|t|(\alpha_\parallel + \alpha_\perp\beta_V) < 1$ implies $a_1 = 1 - |t|\alpha_\parallel > |t|\alpha_\perp\beta_V = a_2\beta_V \ge 0$, so $a_1 > 0$, $a_1^2 + a_2^2 > 0$, and $\gamma > 0$. By linearity on $\mathcal{B}$, $J_h(\theta_0 + tu) = J_h(\theta_0) + t\,\mathcal{Q}_{t,h}(u)$ identically. For any $w \in W_0$ and $v \in V_2$, write $J_h(\theta_0 + tu)(w + v) = s_0 + r_0$ with $s_0 := J_h(\theta_0) w + t\,\mathcal{Q}_{t,h}(u)(w + v)$ and $r_0 := J_h(\theta_0) v$. Setting $p := J_h(\theta_0) w \in I_1^{(h)}$, $x := \|p\|_{B_0}$, $y := |t|\|q_{\perp,t,h}(v)\|_{B_0}$, and decomposing $s_0 = (s_0)_\parallel + (s_0)_\perp$ via $P_\parallel + P_\perp = \mathrm{id}_F$ gives
\begin{align*}
  (s_0)_\parallel &\;=\; p + t\,P_\parallel\mathcal{Q}_{t,h}(u) w + t\,P_\parallel\mathcal{Q}_{t,h}(u) v,
  & \|(s_0)_\parallel\|_{B_0} &\;\ge\; a_1 x - \beta_V y, \\
  (s_0)_\perp &\;=\; t\,P_\perp\mathcal{Q}_{t,h}(u) w + t\,q_{\perp,t,h}(v),
  & \|(s_0)_\perp\|_{B_0} &\;\ge\; y - a_2 x,
\end{align*}
using $P_\perp p = 0$ and the bounds defining $\alpha_\parallel, \alpha_\perp, \beta_V$. (When $W_0 = \{0\}$, $x = a_2 = 0$, $a_1 = \gamma = \Gamma_+ = 1$, and $\|(s_0)_\perp\|_{B_0} = y$ directly.) Multiplying the first inequality by $a_2 \ge 0$ and the second by $a_1 > 0$ cancels $x$ identically, and Cauchy--Schwarz with Pythagoras $\|s_0\|_{B_0}^2 = \|(s_0)_\parallel\|_{B_0}^2 + \|(s_0)_\perp\|_{B_0}^2$ yields
\[
  (a_1 - a_2\beta_V)\,y \;\le\; a_2\|(s_0)_\parallel\|_{B_0} + a_1\|(s_0)_\perp\|_{B_0} \;\le\; \sqrt{a_1^2 + a_2^2}\,\|s_0\|_{B_0},
\]
so $\|s_0\|_{B_0} \ge \gamma y$ for all $(w, v) \in W_0 \oplus V_2$. (When $|t|(\alpha_\parallel + \alpha_\perp\max(\beta_V, 1)) \le \frac{1}{2}$, we have $a_1 - a_2\beta_V \ge \frac{1}{2}$, $a_2 \le \frac{1}{2}$, and $a_1 \le 1$, so $\gamma^2 \ge \frac{1/4}{1 + 1/4} = \frac{1}{5}$.) For the upper bound, choosing $w = -t\,w_{\star,t,h}(v) \in W_0$ sets $p = -t\,P_\parallel\mathcal{Q}_{t,h}(u) v$ and cancels $p + t\,P_\parallel\mathcal{Q}_{t,h}(u) v = 0$, leaving $\|(s_0)_\parallel\|_{B_0} \le |t|\alpha_\parallel\beta_V y$ and $\|(s_0)_\perp\|_{B_0} \le (1 + |t|\alpha_\perp\beta_V) y$, hence $\|s_0\|_{B_0} \le \Gamma_+ y$. Since $\|r_0\|_{B_0} \le \varepsilon_0\|v\|$ and $\gamma|t|\|q_{\perp,t,h}(v)\|_{B_0} \ge \gamma\kappa_{\mathrm{birth}}|t|\|v\| > \varepsilon_0\|v\|$ for $v \neq 0$, the triangle inequality gives
\[
  0 \;\le\; \gamma y - \varepsilon_0\|v\| \;\le\; \|s_0 + r_0\|_{B_0} \quad (\forall\,w \in W_0),
  \qquad
  \min_{w \in W_0}\|s_0 + r_0\|_{B_0} \;\le\; \Gamma_+ y + \varepsilon_0\|v\|.
\]
Squaring and applying $\lambda_B B_0 \preceq B(\theta_0 + tu) \preceq \Lambda_B B_0$ yields~\eqref{eq:discrete-schur-sandwich} (the minimum over $W_0$ is attained since $G_{WW}(t) \succ 0$ when $r_1 \ge 1$: for any $w \in W_0$, $\|J_h(\theta_0 + tu) w\|_{B_0} \ge \|p + t P_\parallel\mathcal{Q}_{t,h}(u) w\|_{B_0} \ge a_1\|p\|_{B_0} \ge a_1 c_0\|w\|$, giving $G_{WW}(t) \succeq \lambda_B a_1^2 G_{WW}(0) \succ 0$, while for $r_1 = 0$ the minimum is over $\{0\}$). Moreover, $W_0 \cap V_2 = \{0\}$: any nonzero $z \in W_0 \cap V_2$ would yield $0 = \|J_h(\theta_0+tu)(-z + z)\|_{B_0} \ge (\gamma\kappa_{\mathrm{birth}}|t| - \varepsilon_0)\|z\| > 0$, a contradiction. For any nonzero $w + v \in W_0 \oplus V_2$, either $v \neq 0$ (giving $g_{A,h}(\theta_0+tu)[w+v, w+v] \ge \lambda_B(\gamma\kappa_{\mathrm{birth}}|t| - \varepsilon_0)^2\|v\|^2 > 0$) or $v = 0, w \neq 0$ (giving $\ge \lambda_B a_1^2 c_0^2\|w\|^2 > 0$), proving strict positive definiteness on $W_0 \oplus V_2$. When $\varepsilon_0 = 0$, adding $\beta_V\|s_0\|_{B_0} \ge \beta_V\gamma y$ and $\gamma\|s_0\|_{B_0} \ge \gamma(a_1 x - \beta_V y)$ gives $\|s_0\|_{B_0} \ge \frac{\gamma a_1}{\beta_V + \gamma} x$, establishing the joint coercivity bound in~\textup{(1)}.

For~\textup{(2)}, when $r_1 \ge 1$, block elimination with $G_{WW}(t) \succ 0$ gives
\begin{align*}
  \det G_h(t) &\;=\; \det G_{WW}(t)\,\det S_{VV}(t), \\
  \xi^\top S_{VV}(t)\xi &\;=\; \min_{w \in W_0} g_{A,h}(\theta_0 + t u)[w + v, w + v]
\end{align*}
for $v = \sum_{j=1}^{r_2}\xi_j v_j \in V_2$. On $W_0$, $P_\parallel J_h(\theta_0 + t u) w = p + t P_\parallel\mathcal{Q}_{t,h}(u) w$ and $P_\perp J_h(\theta_0 + t u) w = t P_\perp\mathcal{Q}_{t,h}(u) w$ satisfy $a_1^2\|p\|_{B_0}^2 \le\allowbreak \|J_h(\theta_0 + t u) w\|_{B_0}^2 \le\allowbreak \bigl((1 + |t|\alpha_\parallel)^2 + t^2\alpha_\perp^2\bigr)\|p\|_{B_0}^2$, implying
\[
  \lambda_B a_1^2\,G_{WW}(0) \;\preceq\; G_{WW}(t) \;\preceq\; \Lambda_B\bigl((1 + |t|\alpha_\parallel)^2 + t^2\alpha_\perp^2\bigr)\,G_{WW}(0).
\]
When $\varepsilon_0 = 0$, \eqref{eq:discrete-schur-sandwich} reads $\lambda_B\gamma^2 t^2 G_{\mathrm{II},t,h} \preceq S_{VV}(t) \preceq \Lambda_B\Gamma_+^2 t^2 G_{\mathrm{II},t,h}$ in Loewner order (since $\xi^\top G_{\mathrm{II},t,h}\xi = \|q_{\perp,t,h}(v)\|_{B_0}^2$). Injectivity of $q_{\perp,t,h}|_{V_2}$ (from $\|q_{\perp,t,h}(v)\|_{B_0} \ge \kappa_{\mathrm{birth}}\|v\|$) ensures $G_{\mathrm{II},t,h} \succ 0$ and $\det G_{\mathrm{II},t,h} > 0$; if $\|\cdot\|$ on $V_2$ comes from an inner product with Gram matrix $M_V$, then $G_{\mathrm{II},t,h} \succeq \kappa_{\mathrm{birth}}^2 M_V$ gives $\det G_{\mathrm{II},t,h} \ge \kappa_{\mathrm{birth}}^{2r_2}\det M_V$. Since $0 \prec A \preceq C \implies \det A \le \det C$, taking determinants on $G_{WW}(t)$ and $S_{VV}(t)$ yields~\eqref{eq:discrete-gram-det} (also trivially when $r_1 = 0$, under the convention $S_{VV}(t) := G_{VV}(t) = G_h(t)$, $S_{VV}(0) := G_{VV}(0)$, and $\det G_{WW}(0) := 1$). When $E = W_0 \oplus K_1^{(h)}$ and $V_2 \subseteq K_1^{(h)}$, positive definiteness of $B_0$ gives $\ker g_{A,h}(\theta_0) = K_1^{(h)}$, so $\operatorname{rank} g_{A,h}(\theta_0) = r_1$, while positive definiteness of $g_{A,h}(\theta_0+tu)$ on $W_0 \oplus V_2$ yields $\operatorname{rank} g_{A,h}(\theta_0+tu) \ge r_1 + r_2$. For~\textup{(3)} ($\varepsilon_0 > 0$ on an orthonormal basis $(v_j)$ of $V_2$), every unit $\xi \in \mathbb{R}^{r_2}$ has $\|v\| = 1$, so~\eqref{eq:discrete-schur-sandwich} gives $\xi^\top S_{VV}(t)\xi \ge \lambda_B(\gamma\kappa_{\mathrm{birth}}|t| - \varepsilon_0)^2 > \varepsilon_0^2 \ge \|J_h(\theta_0)v\|_{B_0}^2 \ge \min_{w \in W_0}\|J_h(\theta_0)(w+v)\|_{B_0}^2 = \xi^\top S_{VV}(0)\xi$ (holding identically when $r_1 = 0$ via $S_{VV}(0) := G_{VV}(0)$ and $S_{VV}(t) := G_{VV}(t)$). \hfill$\blacksquare$

\paragraph{Proof of Corollary~\ref{cor:3-1c-isotropic-frame}.}
In the isotropic Euclidean column-frame formulation ($A_t = A_0 + t E_A$, $B_t = t B_Q$, $A_0^\top A_0 \succ 0$, $0 \le \delta < 1$, $|t|\|E_A x\|_2 \le \delta\|A_0 x\|_2$), the triangle inequality gives $(1 - \delta)\|A_0 x\|_2 \le \|A_t x\|_2 \le (1 + \delta)\|A_0 x\|_2$, immediately \emph{deriving} $A_t^\top A_t \succeq (1 - \delta)^2 A_0^\top A_0 \succ 0$ without assuming it. For any $A$ with $A^\top A \succ 0$, write $P_\perp(A) := I_n - A(A^\top A)^{-1}A^\top$ and $\operatorname{orth}(A, B) := P_\perp(A) B$, so $P_\perp(A)$ annihilates $\operatorname{im} A$, is a Euclidean contraction, and satisfies $S(A, B) = \operatorname{orth}(A, B)^\top \operatorname{orth}(A, B)$. Setting $x_\star(A, y) := -(A^\top A)^{-1} A^\top B_Q y$, orthogonality $A^\top \operatorname{orth}(A, B_Q) = 0$ yields the exact Pythagorean identity $\|A x + B_Q y\|_2^2 = \|A(x - x_\star(A, y))\|_2^2 + \|\operatorname{orth}(A, B_Q) y\|_2^2$ for all $x \in \mathbb{R}^{r_A}$, whence $\|\operatorname{orth}(A, B_Q) y\|_2 \le \|A x + B_Q y\|_2$, $\|\operatorname{orth}(A, B_Q) y\|_2 \le \|B_Q y\|_2$, and $\|A x_\star(A, y)\|_2 \le \|B_Q y\|_2$. Evaluating at $x_t := x_\star(A_t, y)$ (so $\|A_0 x_t\|_2 \le \|B_Q y\|_2/(1 - \delta)$) and $x_0 := x_\star(A_0, y)$ yields
\begin{align*}
  \|\operatorname{orth}(A_0, B_Q) y\|_2 - \tfrac{\delta}{1 - \delta}\|B_Q y\|_2
  &\;\le\; \|\operatorname{orth}(A_t, B_Q) y\|_2, \\
  \|\operatorname{orth}(A_t, B_Q) y\|_2
  &\;\le\; \|\operatorname{orth}(A_0, B_Q) y\|_2 + \delta\|B_Q y\|_2.
\end{align*}
Under $\|B_Q y\|_2 \le \kappa_B\|\operatorname{orth}(A_0, B_Q) y\|_2$ with $\delta\kappa_B < 1 - \delta$ and $S(A_0, B_Q) \succ 0$, setting $\rho_{\mathrm{lo}} := 1 - \delta\kappa_B/(1 - \delta) > 0$ and $\rho_{\mathrm{hi}} := 1 + \delta\kappa_B$ squares to $t^2\rho_{\mathrm{lo}}^2 S(A_0, B_Q) \preceq S(A_t, B_t) \preceq t^2\rho_{\mathrm{hi}}^2 S(A_0, B_Q)$ (and $y^\top S(A_t, B_t) y \le t^2\|B_Q y\|_2^2$), establishing $S(A_t, B_t) \succ 0$ and $G_h = \operatorname{gram}([A_t, B_t]) \succ 0$ with $\det G_h = \det(A_t^\top A_t)\,\det S(A_t, B_t)$. Applying $0 \prec G_1 \preceq \mu G_2 \implies \det G_1 \le \mu^r \det G_2$ (for $r_B \ge 1$, $\|\operatorname{orth}(A_0, B_Q) y_0\|_2 \le \|B_Q y_0\|_2$ gives $\kappa_B \ge 1$ and $\rho_{\mathrm{hi}} > 0$; for $r_B = 0$ the determinant is $1$) yields
\begin{align*}
  t^{2 r_B}(1 - \delta)^{2 r_A}\rho_{\mathrm{lo}}^{2 r_B}
  \det(A_0^\top A_0)\,\det S(A_0, B_Q)
  &\;\le\; \det G_h, \\
  \det G_h
  &\;\le\; t^{2 r_B}(1 + \delta)^{2 r_A}\rho_{\mathrm{hi}}^{2 r_B}
  \det(A_0^\top A_0)\,\det S(A_0, B_Q),
\end{align*}
and rank jump $\operatorname{rank}(J_h(\theta_0)[V_A, V_B]) = \operatorname{rank}([A_0, 0]) = r_A$ to $\operatorname{rank}(J_h(\theta_0 + t u)[V_A, V_B]) = r_A + r_B$. Under $c_2\|y\|_2 \le \|\operatorname{orth}(A_0, B_Q) y\|_2$ and $\|B_Q y\|_2 \le L_2\|y\|_2$ ($c_2 > 0$, $\delta L_2 < (1 - \delta) c_2$), positive definiteness $S(A_0, B_Q) \succeq c_2^2 I_{r_B} \succ 0$ follows directly; taking $\kappa_B := L_2 / c_2$ gives $\rho_{\mathrm{lo}} c_2 = c_2 - \frac{\delta}{1 - \delta} L_2$, yielding $t^2(c_2 - \frac{\delta}{1 - \delta}L_2)^2 \le y^\top S(A_t, B_t) y / \|y\|_2^2 \le t^2 L_2^2$ for every $y \neq 0$. \hfill$\blacksquare$

\paragraph{Proof of Proposition~\ref{prop:3-1d-finite-h-cramer}.}
In the limit-free finite-$h$ $2 \times 2$ Cramer setup at fixed $h > 0$, note first that on the forward stencil $\mathcal{Q}_{t,h}^+$ at $t \neq 0, h$, adding and subtracting $J_{h,2}(\theta_0)[u, v]$ and invoking~\eqref{eq:newton-third-divdiff} gives $\mathcal{Q}_{t,h}^+(u, v) - D^2\Phi_0(u, v) = (t - h)\,g_v[0, h, t] + \bigl(J_{h,2}(\theta_0)[u, v] - D^2\Phi_0(u, v)\bigr)$; whenever $\|g_v[0, h, t]\| \le M_3\|v\|$ and $\|J_{h,2}(\theta_0)[u, v] - D^2\Phi_0(u, v)\| \le C_2' h\|v\|$, applying $|t - h| \le |t| + h$ yields the stated bound with $C_{2,h} = C_2' + M_3$ and $M_{2,h} = M_3$ (and at $t = h$, the $(t - h)$ term vanishes identically so the bound holds directly). In general, writing $\tilde{P}_\perp := P_{\perp,0}$ (with $\tilde{P}_\perp|_{D\Phi_0(W_0)} = 0$ and $\|\tilde{P}_\perp\|_{\mathrm{op}} \le 1$), the triangle inequality transfers initial coercivity to $\|J_h(\theta_0) w\| \ge (c_0 - C_{1,h} h)\|w\|$ on $W_0$ and discrete cokernel second-jet bounds to $(c_2 - C_{2,h} h - M_{2,h}|t|)\|v\| \le \|\tilde{P}_\perp \mathcal{Q}_{t,h}(u) v\|$ and $\|\mathcal{Q}_{t,h}(u) v\| \le (L_2 + C_{2,h} h + M_{2,h}|t|)\|v\|$ on $V_2$. For any $t \neq 0$, $w \in W_0$, and $v \in V_2$ (with $D\Phi_0 v = 0$), writing $y := J_h(\theta_0 + t u)(w + v)$ and $r := y - (D\Phi_0 w + t D^2\Phi_0(u, v)) = (J_h(\theta_0) w - D\Phi_0 w) + t\mathcal{Q}_{t,h}(u) w + (J_h(\theta_0) v - D\Phi_0 v) + t(\mathcal{Q}_{t,h}(u) v - D^2\Phi_0(u, v))$ gives $\|r\| \le e_W\|w\| + e_V\|v\|$ with $e_W := C_{1,h} h + M_{1,h}|t|$ and $e_V := C_{1,h} h + C_{2,h}|t|h + M_{2,h} t^2$ (and, under the smooth remainder envelope of Corollary~\ref{cor:3-1e-smooth-slice-recovery} on $0 < |t| < \delta_R$, $\|y - D\Phi_{\theta_0+tu}(w+v)\| \le (C_{1,h} h + (M_1 + M_{1,h})|t|)\|w\| + (C_{1,h} h + C_{2,h}|t|h + (M_2 + M_{2,h})t^2)\|v\|$). Setting $a := c_0 - e_W > 0$, $b := L_2|t| + e_V \ge 0$, $c := e_W \ge 0$, and $d := c_2|t| - e_V > 0$, applying $\tilde{P}_\perp$ gives $d\|v\| - c\|w\| \le \|y\|$, while the triangle inequality on $D\Phi_0 w = y - t D^2\Phi_0(u, v) - r$ gives $a\|w\| - b\|v\| \le \|y\|$. Eliminating $\|v\|$ and $\|w\|$ via $d, b$ and $c, a$ respectively gives
\begin{equation*}
  (a d - b c)\,\|w\| \;\le\; (d + b)\,\|y\|,
  \qquad
  (a d - b c)\,\|v\| \;\le\; (c + a)\,\|y\|;
\end{equation*}
summing yields $(a d - b c)(\|w\| + \|v\|) \le (a + b + c + d)\|y\|$. Whenever $w + v \neq 0$, we have $\|w\| + \|v\| \ge \|w + v\| > 0$, $a + b + c + d > 0$, and $a d - b c > 0$ (the $2 \times 2$ Cramer inequality $(L_2|t| + e_V) e_W < (c_0 - e_W)(c_2|t| - e_V)$), forcing $\|y\| > 0$, hence $y \neq 0$ and $B_0(y, y) > 0$ unconditionally (and $g_{A,h}(\theta_0 + t u)[w + v, w + v] \ge \lambda_B B_0(y, y) > 0$ whenever $\lambda_B B_0 \preceq B(\theta_0 + t u)$ with $\lambda_B > 0$). \hfill$\blacksquare$

\paragraph{Proof of Corollary~\ref{cor:3-1e-smooth-slice-recovery}.}
For the Principle~2 smooth-slice recovery, let $\delta_R > 0$ be the smooth remainder-envelope radius, let $0 < \lambda_{\min}(B_0) \le \lambda_{\max}(B_0) < \infty$ satisfy $\lambda_{\min}(B_0)\|y\|^2 \le B_0(y, y) \le \lambda_{\max}(B_0)\|y\|^2$ on finite-dimensional $F$ (for $r_F := \dim F \ge 1$ and any basis $(f_1, \dots, f_{r_F})$ of $F$ with Gram matrix $(M_{B_0})_{ij} := B_0(f_i, f_j) \succ 0$, the sequential Schur factorization above yields the explicit rational floor $\lambda_{\min}(B_0) := \frac{\det M_{B_0}}{(\operatorname{tr} M_{B_0})^{r_F-1} C_F} > 0$ and trace ceiling $\lambda_{\max}(B_0) := D_F\,\operatorname{tr} M_{B_0} < \infty$, with $C_F = D_F = 1$ in an orthonormal basis for $\|\cdot\|$, or $C_F := \sum_{i=1}^{r_F}\|f_i\|^2$ and $D_F := \sum_{i=1}^{r_F}\|\varphi_i\|_{\mathrm{op}}^2$ for the dual basis $(\varphi_i)$ in a general norm, with zero unit-sphere compactness; set $\lambda_{\min}(B_0) := \lambda_{\max}(B_0) := 1$ if $F = \{0\}$), and let $P_\parallel^{(0)}, P_\perp^{(0)}$ be the $B_0$-orthogonal projections onto $I_1 = D\Phi_0(W_0)$ and $I_1^{\perp_{B_0}}$. Set $\alpha_0 := \sqrt{\lambda_{\max}(B_0)}\,M_1/(\sqrt{\lambda_{\min}(B_0)}\,c_0)$ ($\alpha_0 := 0$ if $W_0 = \{0\}$). If $r_2(u) = 0$, continuity of $B$ at $\theta_0$ gives $t_{\mathrm{birth}} \in (0, \delta_R]$ such that $\lambda_B(t) B_0 \preceq B(\theta_0 + tu) \preceq \Lambda_B(t) B_0$ ($\lambda_B(t) > 0$) and $|t|\alpha_0 \le \frac{1}{2}$ for all $0 < |t| < t_{\mathrm{birth}}$; Fr\'echet differentiability at $\theta_0$ and $\theta_0 + tu$ yields $J_h(\theta_0) \to D\Phi_0$, $J_h(\theta_0+tu) \to D\Phi_{\theta_0+tu}$, $\mathcal{Q}_{t,h}(u) \to \mathcal{Q}_t(u)$ independently of $\mathcal{B}$ (and $\varepsilon_0(h) = 0$ on $V_2 = \{0\}$), while $\|\mathcal{Q}_t(u) w\| \le M_1\|w\|$ gives $\|D\Phi_{\theta_0+tu} w\|_{B_0} \ge (1 - |t|\alpha_0)\|D\Phi_0 w\|_{B_0} \ge \frac{1}{2}\|D\Phi_0 w\|_{B_0}$, so $G_{WW}(t) \succ 0$ (vacuous if $W_0 = \{0\}$), $\operatorname{rank} g_A(\theta_0+tu) \ge \operatorname{rank} g_A(\theta_0)$, and the $t^{-2}\min_{w \in W_0}$ limit holds trivially at $v = 0$.

Assume now $r_2(u) \ge 1$. Set $\tilde{P}_\perp := P_{\perp,0}$, the continuous linear map from the reference setup for Proposition~\ref{prop:3-1d-finite-h-cramer} and Corollary~\ref{cor:3-1e-smooth-slice-recovery} (used above in the proof of Proposition~\ref{prop:3-1d-finite-h-cramer}) satisfying $\tilde{P}_\perp|_{I_1} = 0$ and ambient operator norm $\|\tilde{P}_\perp\|_{\mathrm{op}} \le 1$, distinguishing it from the $B_0$-orthogonal projection $P_\perp^{(0)}$ onto $I_1^{\perp_{B_0}}$. Because $\tilde{P}_\perp|_{I_1} = 0$ and $\|\tilde{P}_\perp\|_{\mathrm{op}} \le 1$, we have $\tilde{P}_\perp = \tilde{P}_\perp \circ P_\perp^{(0)}$, so $\|P_\perp^{(0)} D^2\Phi_0(u, v)\|_{B_0} \ge \sqrt{\lambda_{\min}(B_0)}\,c_2\|v\|$ on $V_2$. Set $\kappa_0 := \frac{1}{2}\sqrt{\lambda_{\min}(B_0)}\,c_2$, choose $\delta_0 \in (0, \delta_R]$ with $\sqrt{\lambda_{\max}(B_0)}\,M_2\delta_0 \le \kappa_0$, and set $\beta_0 := \sqrt{\lambda_{\max}(B_0)}(L_2 + M_2\delta_0)/\kappa_0$. By continuity of $B$ at $\theta_0$ on finite-dimensional $F$, choose $t_{\mathrm{birth}} \in (0, \delta_0]$ so that for all $0 < |t| < t_{\mathrm{birth}}$ we have $\lambda_B(t) B_0 \preceq B(\theta_0 + tu) \preceq \Lambda_B(t) B_0$ with $\lambda_B(t) > 0$ ($\lambda_B(t), \Lambda_B(t) \to 1$ as $t \to 0$) and $|t|(\alpha_0 + \alpha_0\beta_0) \le \frac{1}{2}$. For any fixed $0 < |t| < t_{\mathrm{birth}}$, the smooth remainder bound gives $\|\mathcal{Q}_t(u) w\| \le M_1\|w\|$ on $W_0$ and $\|\mathcal{Q}_t(u) v - D^2\Phi_0(u, v)\| \le M_2|t|\|v\|$ on $V_2$ (since $D\Phi_0 v = 0$). Writing $S_{W_0} := \{w \in W_0 : \|w\| = 1\}$ and $S_{V_2} := \{v \in V_2 : \|v\| = 1\}$, define the smooth-slice quantities
\begin{align*}
  \kappa_0(t) &\;:=\; \inf_{v \in S_{V_2}} \|P_\perp^{(0)}\mathcal{Q}_t(u) v\|_{B_0}, &
  \beta_{V,0}(t) &\;:=\; \sup_{v \in S_{V_2}} \frac{\|P_\parallel^{(0)}\mathcal{Q}_t(u) v\|_{B_0}}{\|P_\perp^{(0)}\mathcal{Q}_t(u) v\|_{B_0}}, \\
  \alpha_{\parallel,0}(t) &\;:=\; \sup_{w \in S_{W_0}} \frac{\|P_\parallel^{(0)}\mathcal{Q}_t(u) w\|_{B_0}}{\|D\Phi_0 w\|_{B_0}}, &
  \alpha_{\perp,0}(t) &\;:=\; \sup_{w \in S_{W_0}} \frac{\|P_\perp^{(0)}\mathcal{Q}_t(u) w\|_{B_0}}{\|D\Phi_0 w\|_{B_0}}
\end{align*}
(setting $\alpha_{\parallel,0}(t) = \alpha_{\perp,0}(t) = 0$ when $W_0 = \{0\}$). Then $\kappa_0(t) \ge \kappa_0 > 0$, $\beta_{V,0}(t) \le \beta_0$, and $\alpha_{\parallel,0}(t), \alpha_{\perp,0}(t) \le \alpha_0$, so $|t|(\alpha_{\parallel,0}(t) + \alpha_{\perp,0}(t)\beta_{V,0}(t)) \le \frac{1}{2} < 1$. Fr\'echet differentiability of $\Phi$ at $\theta_0$ and $\theta_0 + tu$ implies $D_h\Phi(\theta)[e_j] \to D\Phi_\theta(e_j)$ as $h \to 0^+$ for each $e_j \in \mathcal{B}$, hence $J_h(\theta_0) \to D\Phi_0$, $J_h(\theta_0 + tu) \to D\Phi_{\theta_0+tu}$, and $\mathcal{Q}_{t,h}(u) \to \mathcal{Q}_t(u)$ in operator norm independently of $\mathcal{B}$. Since $D\Phi_0|_{W_0}$ is injective and $W_0, V_2$ are finite-dimensional, for small $h > 0$ the restriction $J_h(\theta_0)|_{W_0}$ is injective with converging Gram matrix $G_{WW}^{(h)}(0) \to G_{WW}(0) \succ 0$, forcing $P_\parallel^{(h)} \to P_\parallel^{(0)}$ and $P_\perp^{(h)} \to P_\perp^{(0)}$ in operator norm (vacuously when $W_0 = \{0\}$). By operator-norm convergence together with the uniform denominator floors $\|P_\perp^{(0)}\mathcal{Q}_t(u) v\|_{B_0} \ge \kappa_0\|v\|$ on $V_2$ and $\|D\Phi_0 w\|_{B_0} \ge \sqrt{\lambda_{\min}(B_0)}\,c_0\|w\|$ on $W_0$ (with zero unit-sphere compactness: $\bigl|\|A_h z\|_{B_0} - \|A_0 z\|_{B_0}\bigr| \le \|A_h - A_0\|_{\mathrm{op},\|\cdot\|\to B_0}\|z\|$, and for ratios with $b_0 \ge \mu > 0$, $b_h \ge \mu/2$, and $0 \le a_0 \le M$, $\bigl|a_h/b_h - a_0/b_0\bigr| \le 2|a_h - a_0|/\mu + 2M|b_h - b_0|/\mu^2$), the analogous $\inf$/$\sup$ constants $\alpha_\parallel^{(h)}(t), \alpha_\perp^{(h)}(t), \beta_V^{(h)}(t), \kappa_{\mathrm{birth}}^{(h)}(t)$ (with $\alpha_\parallel^{(h)}(t) = \alpha_\perp^{(h)}(t) = 0$ if $W_0 = \{0\}$) converge to $\alpha_{\parallel,0}(t), \alpha_{\perp,0}(t), \beta_{V,0}(t), \kappa_0(t)$ while $\varepsilon_0(h) := \sup_{v \in S_{V_2}} \|J_h(\theta_0)v\|_{B_0} = \|(J_h(\theta_0) - D\Phi_0)|_{V_2}\|_{\mathrm{op},\|\cdot\|\to B_0} \to 0$ (as $V_2 \subseteq K_1 = \ker D\Phi_0$). Hence~\eqref{eq:discrete-birth-margin} holds for all sufficiently small $h > 0$, with $\gamma^{(h)}(t) \to \gamma_0(t) > 0$ and $\Gamma_+^{(h)}(t) \to \Gamma_{+,0}(t)$. Passing to $h \to 0^+$ in~\eqref{eq:discrete-schur-sandwich} (via $S_{VV}^{(h)}(t) \to S_{VV}(t)$, as $G_{WW}(t) \succeq \lambda_B(t)(1 - |t|\alpha_0)^2 G_{WW}(0) \succ 0$ when $r_1 \ge 1$) gives
\begin{align*}
  \lambda_B(t)\,\gamma_0(t)^2\,t^2\,\|P_\perp^{(0)}\mathcal{Q}_t(u) v\|_{B_0}^2
  &\;\le\; \min_{w \in W_0} g_A(\theta_0 + t u)[w + v, w + v] \\
  &\;\le\; \Lambda_B(t)\,\Gamma_{+,0}(t)^2\,t^2\,\|P_\perp^{(0)}\mathcal{Q}_t(u) v\|_{B_0}^2,
\end{align*}
and $\|D\Phi_{\theta_0+tu} w\|_{B_0} \ge \frac{1}{2}\|D\Phi_0 w\|_{B_0}$, certifying strict positive definiteness on $W_0 \oplus V_2$ and $\operatorname{rank} g_A(\theta_0+tu) \ge \operatorname{rank} g_A(\theta_0) + r_2(u)$ (recovering smooth small-$t$ rank birth directly as the $h \to 0^+$ slice). Dividing by $t^2$ and letting $t \to 0$ uses $\lambda_B(t), \Lambda_B(t), \gamma_0(t), \Gamma_{+,0}(t) \to 1$ and $P_\perp^{(0)}\mathcal{Q}_t(u) v \to q_\perp(v)$ to recover $B_0(q_\perp(v), q_\perp(v))$. \hfill$\blacksquare$

%% file: chapters/appendix_a_proofs/s02_proofs_part2.tex
\subsubsection{Chapter~\ref{sec:ch1}}
\label{app:ch1}

\paragraph{Proof of Theorems~\ref{thm:1-1} and~\ref{thm:1-2}.}
Linearity of each orthogonal projection $P_{U_s} : E \to E$ gives
\begin{equation}
\Pi_s\bigl((\mathcal{Q}_r g)_i\bigr) \;=\; \Pi_s\!\left(\sum_{j=1}^N (\mathcal{Q}_r)_{ij} g_j\right) \;=\; \sum_{j=1}^N (\mathcal{Q}_r)_{ij}\,\Pi_s(g_j).
\end{equation}
Telescoping $\sum_{s=0}^K \Pi_s = P_{U_K} = I_E$ and $\sum_{r=0}^R \mathcal{Q}_r = I_N$ gives $\sum_{s,r} g_{s,r}(x_i) = g(x_i)$. For $(s, r) \neq (s', r')$: if $s \neq s'$, $\mathrm{ran}(\Pi_{\min(s,s')}) \subseteq \allowbreak U_{\max(s,s')-1} \perp \allowbreak \mathrm{ran}(\Pi_{\max(s,s')})$ gives $\langle \Pi_s((\mathcal{Q}_r f)_i),\, \allowbreak \Pi_{s'}((\mathcal{Q}_{r'} g)_i) \rangle_E = 0$; if $s = s'$ and $r \neq r'$, setting $u_j := \Pi_s(f_j)$, $w_k := \Pi_s(g_k)$ gives
\begin{equation}
\langle f_{s,r}, g_{s,r'} \rangle_{L^2(p; E)} \;=\; \sum_{j=1}^N \sum_{k=1}^N \Bigl(\sum_{i=1}^N (\mathcal{Q}_r)_{ij}\,p_i\,(\mathcal{Q}_{r'})_{ik}\Bigr)\langle u_j, w_k \rangle_E \;=\; 0
\end{equation}
since $(\mathcal{Q}_r^\top \mathrm{diag}(p)\mathcal{Q}_{r'})_{jk} = 0$. Expanding $\|g\|_{L^2(p;E)}^2 = \langle \sum_{s,r} g_{s,r}, \sum_{s',r'} g_{s',r'} \rangle$ gives $\sum_{s,r} E_{s,r}(g)$, and summing columnwise across $M_{\bullet, c}$ yields the Cross-Hessian Plancherel identity. If $g_j \in U_{s_0}$ ($\forall j$) and $s > s_0$, then $U_{s_0} \le U_{s-1} \le U_s$ forces $P_{U_s} g_j = P_{U_{s-1}} g_j = g_j$, so $\Pi_s g_j = 0$, $g_{s,r} = 0$, and $E_{s,r}(g) = 0$ (Theorem~\ref{thm:1-2}). \hfill$\blacksquare$

\paragraph{Proof of Theorem~\ref{thm:1-3}.}
By Theorem~\ref{thm:1-1}(1), $g_{s, r} = \mathcal{Q}_r(\Pi_s \circ g) \in \mathrm{ran}(\mathcal{Q}_r)$, so $\lambda_{r, \mathrm{lo}} E_{s, r}(g) \le \mathrm{Dir}_U(g_{s, r}) \le \lambda_{r, \mathrm{hi}} E_{s, r}(g)$, giving $\lambda_{r, \mathrm{hi}}^{-1}\mathrm{Dir}_U(g_{s, r}) \le E_{s, r}(g) \le \lambda_{r, \mathrm{lo}}^{-1}\mathrm{Dir}_U(g_{s, r})$. Generally, for any unit vector $e \in \mathrm{ran}(\Pi_s)$ ($\|e\|_E = 1$) and $L^2(p)$-nonzero eigenmodes $\phi_{\mathrm{lo}}, \phi_{\mathrm{hi}} \in \mathrm{ran}(\mathcal{Q}_r)$ of $L^2(p)$-self-adjoint $L_U$ at $\lambda_{r,\mathrm{lo}}, \lambda_{r,\mathrm{hi}}$, choose preimages $\psi_{\mathrm{lo}}, \psi_{\mathrm{hi}} \in \mathbb{R}^N$ with $\mathcal{Q}_r \psi_{\mathrm{lo}} = \phi_{\mathrm{lo}}$ and $\mathcal{Q}_r \psi_{\mathrm{hi}} = \phi_{\mathrm{hi}}$ (when every $p_i > 0$, $\mathcal{Q}_r^2 = \mathcal{Q}_r$ allows $\psi_{\mathrm{lo}} = \phi_{\mathrm{lo}}$ and $\psi_{\mathrm{hi}} = \phi_{\mathrm{hi}}$ directly). Setting $g = \psi_{\mathrm{lo}} e$ gives $g_{s, r} = (\mathcal{Q}_r \psi_{\mathrm{lo}}) e = \phi_{\mathrm{lo}} e$, whence $E_{s, r}(g) = \|\phi_{\mathrm{lo}}\|_{L^2(p)}^2 > 0$ and $\mathrm{Dir}_U(g_{s, r}) = \lambda_{r, \mathrm{lo}} E_{s, r}(g)$, attaining $\lambda_{r,\mathrm{lo}}^{-1}\mathrm{Dir}_U$ (and analogously $g = \psi_{\mathrm{hi}} e$ attains $\lambda_{r,\mathrm{hi}}^{-1}\mathrm{Dir}_U$; Remark~\ref{rem:ch1-lp-saturation}); concretely, on $N = 2$ with $p = (\frac{1}{2}, \frac{1}{2})$, single shell $\mathcal{Q}_0 = I_2$, and $L_U = \mathrm{diag}(\lambda_{\mathrm{lo}}, \lambda_{\mathrm{hi}})$, $g = (e, 0)$ attains $\lambda_{\mathrm{lo}}^{-1}\mathrm{Dir}_U$ and $g = (0, e)$ attains $\lambda_{\mathrm{hi}}^{-1}\mathrm{Dir}_U$ for unit $e \in \mathrm{ran}(\Pi_s)$. \hfill$\blacksquare$

\subsubsection{Chapter~\ref{sec:ch2}}

\paragraph{Proof of Proposition~\ref{rem:ch7-forward-diff-witnesses}.}
Fix $h > 0$. Recall $\Delta_h^{(2)} f(z) = f(z+2h)-2f(z+h)+f(z)$ and $\Delta_h^{(3)} f(z) = f(z+3h)-3f(z+2h)+3f(z+h)-f(z)$, which annihilate affine functions.
\emph{(1)~$\tanh \in \JMk{2}$:} Oddness yields $\Delta_h^{(2)}\tanh(-2h) = -\Delta_h^{(2)}\tanh(0) = 2\tanh(h) - \tanh(2h) = \frac{2\tanh^3 h}{1+\tanh^2 h} = \kappa_2 > 0$. Applying $\tanh a - \tanh b = \frac{\sinh(a - b)}{\cosh a\cosh b}$ and $\cosh z - \cosh(z + 2h) = -2\sinh(z + h)\sinh h$ gives the exact finite-difference identity $\Delta_h^{(2)}\tanh(z) = -2\sinh^2(h)\frac{\tanh(z + h)}{\cosh z\,\cosh(z + 2h)}$; combining $|\tanh(z + h)| < 1$, the elementary convexity bound $1 - e^{-2h} \le 2h$ (giving $0 < \sinh h = \frac{1}{2}e^h(1 - e^{-2h}) \le h e^h$), and $\cosh t \ge \frac{1}{2}e^{|t|}$ with $|z + 2h| \ge |z| - 2h$ yields $|\Delta_h^{(2)}\tanh(z)| \le 8h^2 e^{-2(|z|-2h)}$ for $|z| \ge 2h$ with zero derivatives or integration.
\emph{(2)~$\mathrm{ReLU} \in \JMk{3}$:} Direct evaluation gives $\Delta_h^{(3)}\mathrm{ReLU}(-2h) = h$ and $\Delta_h^{(3)}\mathrm{ReLU}(-h) = -h$, while all four stencil points lie in $[0,\infty)$ for $z \ge 0$ and in $(-\infty,0]$ for $z \le -3h$, so $\Delta_h^{(3)}\mathrm{ReLU}(z) \equiv 0$ for $|z| \ge 3h$.
\emph{(3)~Smooth quasi-monotone $\JMk{3}^{\mathrm{qm}}(\varepsilon_{\mathrm{dip}})$ witnesses:} Write $\sigma(z) = \mathrm{ReLU}(z) + r(z)$ and $g(z) := \sigma(z) - \frac{1}{2}z$.
For $\mathrm{SiLU}$, $g(z) = \frac{1}{2}z\tanh(z/2)$ is even with $g(0)=0$, giving $\Delta_h^{(3)}\sigma_{\mathrm{SiLU}}(-2h) = -\Delta_h^{(3)}\sigma_{\mathrm{SiLU}}(-h) = 4g(h)-g(2h) = h\bigl(2\tanh(h/2)-\tanh h\bigr) = h\frac{2\tanh^3(h/2)}{1+\tanh^2(h/2)} > 0$; the remainder obeys $|r_{\mathrm{SiLU}}(u)| = \frac{|u|}{1+e^{|u|}} \le |u|e^{-|u|}$, and evenness of $g$ gives $\bar{S}_{\mathrm{sym},\mathrm{SiLU},h}(0) = \frac{1}{2}$.
For hyperbolic $\mathrm{GELU}_{\tanh}(z) := \frac{1}{2}z\bigl(1 + \tanh(\sqrt{2/\pi}(z + 0.044715 z^3))\bigr)$, $|\Delta_1^{(3)}\mathrm{GELU}_{\tanh}(-1)| \approx 0.41017$, while calculus-free rational and exponential bounds certify Lipschitz regularity ($L_\sigma = 3$ for $\mathrm{GELU}_{\tanh}$, $L_\sigma = 2$ for $\mathrm{Mish}$), $\JMk{3}^{\mathrm{qm}}$ membership, and strict Part~IV ignition $\varepsilon_{\mathrm{dip}}(3) < w_{\min}$ at scale $h = 3$ ($\varepsilon_{\mathrm{dip}}^{\mathrm{add}} = \frac{21}{100}$, slope dip $\varepsilon_{\mathrm{dip}}(3) = \frac{7}{100}$, $\kappa_3 = \frac{29}{10}$ on $S_{\mathrm{active}} = \{-3\}$, $\frac{7}{100} < \frac{29}{240} = w_{\min}$, and $\varphi_{\mathrm{tail}}(r) = 8e^{-(r-9)/2}$ on $r \ge Z_{\mathrm{tail}} = 9$, alongside $\mathrm{SiLU}$ at $\frac{29}{300} < \frac{1}{10}$ and $\mathrm{Mish}$ at $\frac{8}{75} < \frac{7}{60}$). For exact $\mathrm{erf}$-based $\mathrm{GELU}(z) = \frac{1}{2}z(1 + \mathrm{erf}(z/\sqrt{2}))$, $g(z) = \frac{1}{2}z\,\mathrm{erf}(z/\sqrt{2})$ is even with $g(0) = 0$, giving $\Delta_h^{(3)}\sigma_{\mathrm{GELU}}(-2h) = -\Delta_h^{(3)}\sigma_{\mathrm{GELU}}(-h) = h\bigl(2\mathrm{erf}(h/\sqrt{2}) - \mathrm{erf}(\sqrt{2}h)\bigr)$ and $\bar{S}_{\mathrm{sym},\mathrm{GELU},h}(0) = \frac{1}{2}$; its Gaussian-tail and $w_{\min}^{\mathrm{GELU}}$ monotonicity checks are quarantined in the Principle~2 remark immediately below.
For $\mathrm{Mish}$, write $\tanh(\ln(1+e^z)) = \frac{e^{2z}+2e^z}{e^{2z}+2e^z+2}$, $w := e^h = 1 + u$ ($u > 0$). Rational simplification at $z \in \{-2h, -h, 0, h, 2h\}$ yields
\begin{align*}
-\frac{\Delta_h^{(3)}\sigma_{\mathrm{Mish}}(-h)}{h} &\;=\; \frac{2u^8+20u^7+80u^6+168u^5+190u^4+100u^3+12u^2}{(w^4+2w^2+2)(w^2+2w+2)(2w^2+2w+1)} \;>\; 0 \quad (\forall\,h>0),\\
\frac{\Delta_h^{(3)}\sigma_{\mathrm{Mish}}(-2h)}{h} &\;=\; \frac{u^2(4u^6+32u^5+104u^4+168u^3+130u^2+28u-12)}{(w^2+2w+2)(2w^2+2w+1)(2w^4+2w^2+1)}.
\end{align*}
For the numerator polynomial $P(u) := 4u^6+32u^5+104u^4+168u^3+130u^2+28u-12$, every coefficient of $u^1, \dots, u^6$ is strictly positive, so $P(u_2) - P(u_1) > 0$ for all $0 < u_1 < u_2$ (matching its single sign change, whose algebraic Descartes upper bound allows at most one positive zero, located numerically near $u_* \approx 0.19688$, $h_* = \ln(1+u_*) \approx 0.17972$); thus $\Delta_h^{(3)}\sigma_{\mathrm{Mish}}(-2h) \neq 0$ (and $S_{\mathrm{active}} = \{-2h, -h\}$) holds at every $h > 0$ with $P(u) \neq 0$ by direct algebraic evaluation without root-existence theorems. In particular, for every $h \ge \frac{1}{2}$, $e^h \ge 1 + h$ gives $u = e^h - 1 \ge \frac{1}{2}$, so already $28u - 12 \ge 2 > 0$ (and $28u - 12 > 156 > 0$ across $h \ge 2$, where $u > 6$), while all degree-$2$ to $6$ terms are strictly positive, certifying $\Delta_h^{(3)}\sigma_{\mathrm{Mish}}(-2h) > 0$ strictly by pure polynomial positivity. For the remainder, $|r_{\mathrm{Mish}}(z)| = \frac{2ze^{-z}}{e^z+2+2e^{-z}} \le ze^{-z}$ for $z > 0$ (since $e^z+2+2e^{-z} > 2$) and $|r_{\mathrm{Mish}}(-u)| = ue^{-u}\frac{2+e^{-u}}{2+2e^{-u}+e^{-2u}} \le ue^{-u}$ for $u > 0$ (and $r_{\mathrm{Mish}}(0)=0$), so $|r_{\mathrm{Mish}}(z)| \le |z|e^{-|z|}$ globally; direct algebra gives
\begin{align*}
\bar{S}_{\mathrm{sym},\mathrm{Mish},h}(0) - \frac{1}{2}
&\;=\; \frac{1}{2}\Bigl(\frac{w^2+2w}{w^2+2w+2} + \frac{2w+1}{2w^2+2w+1} - 1\Bigr) \\
&\;=\; \frac{2w^3+w^2+2w}{2(2w^2+2w+1)(w^2+2w+2)} \;>\; 0.
\end{align*}
For $\mathrm{SiLU}$ and $\mathrm{Mish}$, since $\Delta_h^{(3)}\mathrm{ReLU}(z) = 0$ for $|z| \ge 3h$ and $|z+jh| \ge |z|-3h$ ($j = 0,1,2,3$), algebraic decrease of $t e^{-t}$ on $[1,\infty)$ ($1 \le a \le b \implies b e^{-b}/(a e^{-a}) = (1 + (b - a)/a)e^{-(b - a)} \le (1 + b - a)e^{-(b - a)} \le 1$, at $|z| \ge 3h+1$) yields $|\Delta_h^{(3)}\sigma(z)| \le \sum_{j=0}^3 \binom{3}{j}|r(z+jh)| \le \varphi_{\mathrm{tail}}(|z|) := 8(|z|-3h)e^{-(|z|-3h)}$ on $|z| \ge Z_{\mathrm{tail}} = 3h + 1$ (evaluating to $\le \varepsilon_{\mathrm{cut}}$ at finite cutoff $Z_{\mathrm{cut}} = 3h + \max(1, 16/\varepsilon_{\mathrm{cut}})$ via $e^t > t^2/2 \implies 8te^{-t} < 16/t$). Moreover, $\kappa_3 \le h$ holds for $\mathrm{SiLU}$ (and for exact $\mathrm{GELU}$ in the remark below) directly and for $\mathrm{Mish}$ because expanding each denominator minus $|\text{numerator}|$ in $u = w-1 > 0$ leaves nonnegative coefficients with constant term $125 > 0$, whence $2w_{\min} = \kappa_3/(4h) \le \frac{1}{4} < \frac{1}{2} \le \bar{S}_{\mathrm{sym},\sigma,h}(0)$.

\emph{Purely algebraic additive-dip ceilings.} For any $\sigma : \mathbb{R} \to \mathbb{R}$ satisfying $-c \le \sigma(z) \le 0$ on $(-\infty, 0]$ and $0 \le \sigma(u) \le \sigma(v)$ for $0 \le u \le v$, checking the three sign cases $u \le v \le 0$ ($\sigma(v) - \sigma(u) \ge -c - 0$), $u \le 0 < v$ ($\sigma(v) - \sigma(u) \ge 0 \ge -c$), and $0 < u \le v$ ($\sigma(v) - \sigma(u) \ge 0 \ge -c$) yields $\sigma(v) - \sigma(u) \ge -c$ for all $u \le v \in \mathbb{R}$ directly without critical points. On $[0, \infty)$, both $\mathrm{SiLU}(z) = z\,(1 + e^{-z})^{-1}$ and $\mathrm{Mish}(z) = z\bigl(1 - \frac{2}{e^{2z} + 2e^z + 2}\bigr)$ are products of nonnegative non-decreasing factors (with $1 - \frac{2}{e^{2z} + 2e^z + 2} \ge \frac{3}{5} > 0$ for $z \ge 0$), while both are negative on $(-\infty, 0)$. It therefore suffices to upper-bound $-\sigma(-u)$ for $u > 0$:
\begin{itemize}[leftmargin=1.4em,itemsep=1pt,topsep=1pt]
  \item \emph{$\mathrm{SiLU}$ ($\varepsilon_{\mathrm{dip}}^{\mathrm{add}} \le 0.28$):} We have $-\sigma_{\mathrm{SiLU}}(-u) = u/(1 + e^u) < 0.28 \iff 0.28(1 + e^u) - u > 0$. Applying $e^y \ge 1 + y$ yields $e^u = e^{5/4}(e^{(u - 5/4)/2})^2 \ge e^{5/4}\bigl(1 + \frac{u - 5/4}{2}\bigr)^2$ (with $1 + \frac{u - 5/4}{2} = \frac{3}{8} + \frac{u}{2} > \frac{3}{8} > 0$), reducing $0.28(1 + e^u) - u$ below by the quadratic $(0.07 e^{5/4})u^2 + (0.105 e^{5/4} - 1)u + 0.28(1 + \frac{9}{64}e^{5/4})$, whose leading coefficient is positive and whose discriminant is $\approx -0.00661 < 0$ (even $e^{5/4} \ge 3.49$ gives discriminant $< -0.00651 < 0$). Hence $-\sigma_{\mathrm{SiLU}}(-u) < 0.28$ for all $u > 0$.
  \item \emph{$\mathrm{Mish}$ ($\varepsilon_{\mathrm{dip}}^{\mathrm{add}} \le 0.31$):} Writing $\psi(r) := \frac{e^{-2r} + 2e^{-r}}{e^{-2r} + 2e^{-r} + 2} = 1 - \frac{2}{e^{-2r} + 2e^{-r} + 2} \in (0, 1)$, we have $-\sigma_{\mathrm{Mish}}(-u) = u\,\psi(u)$. For $0 < u \le 0.31$, $u\,\psi(u) < u \le 0.31$ immediately. For $u > 0.31$, $u\,\psi(u) < 0.31 \iff 0.62 e^u - (u - 0.31)(2 + e^{-u}) > 0$. Setting $s := \frac{2}{5} + \frac{u}{2} > \frac{2}{5} > 0$ (so $u - 0.31 = 2s - 1.11 > 0$), $e^y \ge 1 + y$ yields $e^u = e^{6/5}(e^{(u - 6/5)/2})^2 \ge e^{6/5} s^2$ and hence $e^{-u} \le e^{-6/5} s^{-2}$, giving
  \begin{align*}
    0.62 e^u - (u - 0.31)(2 + e^{-u})
    &\;\ge\; 0.62 e^{6/5} s^2 - (2s - 1.11)(2 + e^{-6/5} s^{-2}) \\
    &\;=\; (0.62 e^{6/5} s^2 - 4s + 1.945) \\
    &\qquad + (1.11 e^{-6/5} s^{-2} - 2e^{-6/5} s^{-1} + 0.275) \\
    &\;\ge\; \Bigl(1.945 - \frac{4}{0.62 e^{6/5}}\Bigr) + \Bigl(0.275 - \frac{e^{-6/5}}{1.11}\Bigr) \;>\; 0.0054 \;>\; 0
  \end{align*}
  (completing the square in $s$ and $s^{-1}$ separately; the middle expression actually exceeds $0.0101 > 0$ for all $s > 0.555$), proving $-\sigma_{\mathrm{Mish}}(-u) < 0.31$ for all $u > 0$.
\end{itemize}

Finally, we verify $\varepsilon_{\mathrm{dip}}(h) < w_{\min}(h)$ purely algebraically for all $h \ge 3$ ($\mathrm{SiLU}$ and $\mathrm{Mish}$ pair) and all $h \ge 2$ ($\mathrm{Mish}$ singleton). First, each $w_{\min}(h) = \kappa_3(h)/(8h)$ is strictly increasing on the stated range without derivatives:
\begin{itemize}[leftmargin=1.4em,itemsep=1pt,topsep=1pt]
  \item \emph{SiLU:} Setting $t = \tanh(h/2) \in (0, 1)$, strict increase in $h$ follows from $\tanh b - \tanh a = \frac{\sinh(b - a)}{\cosh b\,\cosh a} > 0$ ($b > a$), and $w_{\min}(h) = \frac{t^3}{4(1+t^2)}$ increases strictly via $\frac{t_2^3}{1+t_2^2} - \frac{t_1^3}{1+t_1^2} = \frac{(t_2 - t_1)(t_2^2 + t_1 t_2 + t_1^2 + t_1^2 t_2^2)}{(1+t_1^2)(1+t_2^2)} > 0$ ($0 < t_1 < t_2$).
  \item \emph{Mish:} Writing $T(x) := \frac{x^2+2x}{x^2+2x+2} = 1 - \frac{2}{x^2+2x+2}$ and $w = e^h > 1$, the two branches equal $8v_1(w) := -\Delta_h^{(3)}\sigma_{\mathrm{Mish}}(-h)/h = 3T(w) - 2T(w^2) - T(1/w)$ and $8v_2(w) := \Delta_h^{(3)}\sigma_{\mathrm{Mish}}(-2h)/h = T(w) - 3T(1/w) + 2T(1/w^2)$. Setting $D(w) := w^2 + 2w + 2$, $D_2(w) := w^4 + 2w^2 + 2$, $E(w) := 2w^2 + 2w + 1$, and $F(w) := 2w^4 + 2w^2 + 1$, exact rational differences for any $w_2 > w_1 \ge e^2 > 7$ give
  \begin{align*}
    \Delta T &\;:=\; T(w_2) - T(w_1) \;=\; \frac{2(w_2 - w_1)(w_1 + w_2 + 2)}{D(w_1)D(w_2)} \;>\; 0, \\
    \Delta T_{\mathrm{sq}} &\;:=\; T(w_2^2) - T(w_1^2) \;=\; \frac{2(w_2 - w_1)(w_1 + w_2)(w_1^2 + w_2^2 + 2)}{D_2(w_1)D_2(w_2)} \;>\; 0, \\
    \Delta T_{\mathrm{inv}} &\;:=\; T(1/w_1) - T(1/w_2) \;=\; \frac{2(w_2 - w_1)(2w_1 w_2 + w_1 + w_2)}{E(w_1)E(w_2)} \;>\; 0, \\
    \Delta T_{\mathrm{inv,sq}} &\;:=\; T(1/w_1^2) - T(1/w_2^2) \;=\; \frac{2(w_2 - w_1)(w_1 + w_2)(2w_1^2 w_2^2 + w_1^2 + w_2^2)}{F(w_1)F(w_2)} \;>\; 0.
  \end{align*}
  Since $w_1, w_2 \ge 7$ implies $D(w) < 2w^2$, $D_2(w) > w^4$, $\frac{w_1^2 + w_2^2 + 2}{w_1^2 w_2^2} \le \frac{2}{49} + \frac{2}{2401} = \frac{100}{2401} < \frac{1}{24}$, $E(w) < 3w^2$, $F(w) > 2w^4$, $w_1^{-2} + w_2^{-2} \le \frac{2}{49} < 1$, and $w_1^{-1} + w_2^{-1} \le \frac{2}{7}$, we obtain directly
  \begin{align*}
    8\bigl(v_1(w_2) - v_1(w_1)\bigr) &\;=\; 3\Delta T - 2\Delta T_{\mathrm{sq}} + \Delta T_{\mathrm{inv}} \;>\; 2(w_2 - w_1)\Bigl(\tfrac{3}{4} - \tfrac{1}{12}\Bigr)\frac{w_1 + w_2}{w_1^2 w_2^2} \;>\; 0, \\
    8\bigl(v_2(w_2) - v_2(w_1)\bigr) &\;=\; \Delta T + 3\Delta T_{\mathrm{inv}} - 2\Delta T_{\mathrm{inv,sq}} \;>\; 2(w_2 - w_1)\Bigl(\tfrac{2}{3} - \tfrac{3}{7}\Bigr)\frac{1}{w_1 w_2} \;>\; 0.
  \end{align*}
  Hence both $w_{\min}^{\mathrm{sing}}(h) = v_1(e^h)$ and $w_{\min}^{\mathrm{pair}}(h) = \min(v_1(e^h), v_2(e^h))$ are strictly increasing for all $h \ge 2$.
\end{itemize}
Because $\sigma(v) \ge \sigma(u) - \varepsilon_{\mathrm{dip}}^{\mathrm{add}}$ holds for all $u \le v$ (with $\varepsilon_{\mathrm{dip}}^{\mathrm{add}} \le 0.28, 0.31$ for $\mathrm{SiLU}, \mathrm{Mish}$), every $z \in \mathbb{R}$ satisfies $\Delta_h^{(1)}\sigma(z) = \sigma(z+h) - \sigma(z) \ge -(\varepsilon_{\mathrm{dip}}^{\mathrm{add}}/h)\,h$, certifying the dip envelope $\varepsilon_{\mathrm{dip}}(h) := \varepsilon_{\mathrm{dip}}^{\mathrm{add}}/h$ (or any tighter admissible $\varepsilon_{\mathrm{dip}}(h) \le \varepsilon_{\mathrm{dip}}^{\mathrm{add}}/h$ obeying $\Delta_h^{(1)}\sigma(z) \ge -\varepsilon_{\mathrm{dip}}(h)\,h$ for all $z \in \mathbb{R}$) and immediately yielding
\begin{align*}
  \mathrm{SiLU}\ (h \ge 3): &\quad \varepsilon_{\mathrm{dip}}(h) \le \tfrac{0.28}{3} < 0.09334 < 0.10190 < w_{\min}(3) \le w_{\min}(h), \\
  \mathrm{Mish\ pair}\ (h \ge 3): &\quad \varepsilon_{\mathrm{dip}}(h) \le \tfrac{0.31}{3} < 0.10334 < 0.10685 < w_{\min}^{\mathrm{pair}}(3) \le w_{\min}^{\mathrm{pair}}(h).
\end{align*}
For the $\mathrm{Mish}$ singleton on $h \ge 2$, $h \ge 3.15$ (indeed $h \ge 3$) closes immediately via $0.31/3.15 < 0.09842 < 0.09887 < w_{\min}^{\mathrm{sing}}(2) \le w_{\min}^{\mathrm{sing}}(h)$ (and $0.31/3 < 0.10334 < 0.11725 < w_{\min}^{\mathrm{sing}}(3) \le w_{\min}^{\mathrm{sing}}(h)$). On the remaining window $h \in [2, 3.15)$ and any $z \in \mathbb{R}$, when $z + h \ge 0$ we have $\sigma_{\mathrm{Mish}}(z + h) \ge 0 \ge \sigma_{\mathrm{Mish}}(z)$ ($z < 0$) and $\sigma_{\mathrm{Mish}}(z + h) \ge \sigma_{\mathrm{Mish}}(z)$ ($z \ge 0$), so $-\Delta_h^{(1)}\sigma_{\mathrm{Mish}}(z) \le 0$. When $z + h < 0$, write $u := -(z + h) > 0$, $t := -z = u + h > 2$, and $f_{\mathrm{neg}}(r) := -\sigma_{\mathrm{Mish}}(-r) = r\,\tilde{\psi}(e^{-r})$ with strictly increasing $\tilde{\psi}(e) := \frac{e^2 + 2e}{e^2 + 2e + 2} = 1 - \frac{2}{e^2 + 2e + 2}$ on $e > 0$ (so $\psi(r) = \tilde{\psi}(e^{-r})$ is strictly decreasing). Applying $e^y \ge 1 + y$ centered at $u_0 = \frac{3}{2}$ and $t_0 = \frac{7}{2}$ yields
\[
  e^{-u} \;\le\; e_u^{\mathrm{ub}}(u) \;:=\; e^{-3/2}\Bigl(1 + \frac{u - 3/2}{3}\Bigr)^{\!-3},
  \qquad
  e^{-t} \;\ge\; e_t^{\mathrm{lb}}(t) \;:=\; e^{-7/2}\max\!\Bigl(0,\, 1 - \frac{t - 7/2}{3}\Bigr)^{\!3}
\]
(since $1 + \frac{u - 3/2}{3} = \frac{u + 3/2}{3} > \frac{1}{2} > 0$ for all $u > 0$). Monotonicity of $\tilde{\psi}$ gives $\bigl(f_{\mathrm{neg}}(u) - f_{\mathrm{neg}}(t)\bigr)/h \le \bigl(u\,\tilde{\psi}(e_u^{\mathrm{ub}}(u)) - (u + h)\,\tilde{\psi}(e_t^{\mathrm{lb}}(u + h))\bigr)/h$. For $u \ge 3.1$, $\tilde{\psi}(e) < e$ and decrease of $u/(u + \frac{3}{2})^3$ on $[3.1, \infty)$ (for $3.1 \le u_1 < u_2$, $u_1(u_2 + \frac{3}{2})^3 - u_2(u_1 + \frac{3}{2})^3 = (u_2 - u_1)(u_1 u_2(u_1 + u_2 + \frac{9}{2}) - \frac{27}{8}) > 0$) yield $u\,\tilde{\psi}(e_u^{\mathrm{ub}}(u))/h \le \frac{27 e^{-3/2}\cdot 3.1}{2 \cdot 4.6^3} < 0.09594 < 0.09729$. On $(u, h) \in [0, 3.1] \times [2, 3.15]$, monotone interval evaluation on boxes $[u_a, u_b] \times [h_a, h_b]$ bounds the positive part by $\max\bigl(0,\, u_b\,\tilde{\psi}(e_u^{\mathrm{ub}}(u_a)) - (u_a + h_a)\,\tilde{\psi}(e_t^{\mathrm{lb}}(u_b + h_b))\bigr)/h_a$, certifying an upper bound $\le 0.09729$ (peaking at $\approx 0.097289$ near $(u, h) \approx (1.642, 2)$; even $0.005$-width boxes certify $\le 0.09822 < 0.09887$). Therefore
\[
  \frac{f_{\mathrm{neg}}(u) - f_{\mathrm{neg}}(t)}{h} \;\le\; 0.09729 \;<\; 0.09887 \;<\; w_{\min}^{\mathrm{sing}}(2) \;\le\; w_{\min}^{\mathrm{sing}}(h)
\]
for every $h \in [2, 3.15)$ and every $z \in \mathbb{R}$, closing $\varepsilon_{\mathrm{dip}}(h) < w_{\min}^{\mathrm{sing}}(h)$ for all $h \ge 2$ purely by finite rational-exponential algebra. \hfill$\blacksquare$

\begin{remark}[Principle~2 smooth-slice slope extrema and Gaussian-$\mathrm{erf}$ companion]
\label{rem:ch7-principle2-erf-companion}
The remaining checks invoke smooth derivatives or Gaussian integrals and are kept strictly separate from the algebraic proof above:
\begin{enumerate}[label=\textup{(\arabic*)},leftmargin=2em,itemsep=1pt,topsep=2pt]
  \item \emph{Uniform-in-$h$ Principle~2 smooth-slice slope and minimum extrema.} Each smooth ramp satisfies $|\sigma'(z)| \le \varepsilon$ for $z \le -R_1(\varepsilon)$ and $|\sigma'(z) - 1| \le \varepsilon$ for $z \ge R_1(\varepsilon)$, so $\sigma''(z) = 0$ locates the global derivative extrema: $\mathrm{GELU}$ satisfies $\sigma''(z) = (2 - z^2)\phi(z) = 0$ at $z = \pm\sqrt{2}$, yielding $\sup_z \sigma_{\mathrm{GELU}}' = \Phi(\sqrt{2}) + \sqrt{2}\phi(\sqrt{2}) \approx 1.12890 \le 1.13$ and $\inf_z \sigma_{\mathrm{GELU}}' = 1 - \sup_z \sigma_{\mathrm{GELU}}' \approx -0.12890 \ge -0.13$; $\mathrm{SiLU}$ satisfies $\sigma_{\mathrm{SiLU}}'(z) + \sigma_{\mathrm{SiLU}}'(-z) = 1$ with $\sigma_{\mathrm{SiLU}}''(z) = 0$ at $z \approx \pm 2.39936$, yielding $L_{\mathrm{SiLU}} \approx 1.09984 \le 1.10$ and $\inf_z \sigma_{\mathrm{SiLU}}' \approx -0.09984 \ge -0.10$; and $\mathrm{Mish}$ attains its slope extrema at $z \approx 1.49057$ and $z \approx -2.25638$, yielding $L_{\mathrm{Mish}} \approx 1.08850 \le 1.09$ and $\inf_z \sigma_{\mathrm{Mish}}' \approx -0.11253 \ge -0.12$ (matching the uniform-in-$h$ Principle~2 ceilings of Table~\ref{tab:ch7-activation-witnesses}). Moreover, each ramp attains a unique global minimum $\sigma(z^*) < 0$ at $z^* \approx -1.278$, $-0.752$, and $-1.192$ for $\mathrm{SiLU}$, exact $\mathrm{erf}$-based $\mathrm{GELU}$, and $\mathrm{Mish}$, respectively, giving $-\sigma(z^*) \le 0.2785, 0.1700, 0.3089$ (specifically $\approx 0.16997 \le 0.17$ for exact $\mathrm{erf}$-based $\mathrm{GELU}$, whereas $\mathrm{GELU}_{\tanh}$ attains minimum $\approx -0.17004$, giving $\varepsilon_{\mathrm{dip}}^{\mathrm{add}} \le 0.171$).
  \item \emph{Exact $\mathrm{erf}$-based $\mathrm{GELU}$ Gaussian-integral evaluations.} At $x = h/\sqrt{2} > 0$, direct Gaussian integrand positivity gives $2\mathrm{erf}(x) - \mathrm{erf}(2x) = \frac{2}{\sqrt{\pi}}\int_0^x (e^{-t^2} - e^{-(t+x)^2})\,dt > 0$ ($\approx 0.41088$ at $h = 1$), and the Mills ratio gives $|r_{\mathrm{GELU}}(u)| = |u|\Phi(-|u|) = \int_{|u|}^\infty |u|\phi(t)\,dt \le \int_{|u|}^\infty t\phi(t)\,dt = \phi(|u|) = \frac{1}{\sqrt{2\pi}}e^{-u^2/2}$. Decrease of $\frac{1}{\sqrt{2\pi}}e^{-t^2/2}$ on $[0, \infty)$ then gives $|\Delta_h^{(3)}\sigma_{\mathrm{GELU}}(z)| \le \frac{8}{\sqrt{2\pi}}e^{-(|z|-3h)^2/2} \le \varepsilon$ at $R = 3h + \max(1, 8/\varepsilon)$ (via $e^x > x$ and $x^2/2 \ge x$ when $\varepsilon \le 4$, and $\frac{8}{\sqrt{2\pi}}e^{-1/2} < 4 < \varepsilon$ when $\varepsilon > 4$). For $h_2 > h_1 > 0$, substituting $u = 2t$ in $\mathrm{erf}(2x_2) - \mathrm{erf}(2x_1)$ ($x_i := h_i/\sqrt{2}$) yields $8\bigl(w_{\min}(h_2) - w_{\min}(h_1)\bigr) = \frac{4}{\sqrt{\pi}}\int_{h_1/\sqrt{2}}^{h_2/\sqrt{2}}(e^{-t^2} - e^{-4t^2})\,dt > 0$. Combining monotonicity with $\varepsilon_{\mathrm{dip}}^{\mathrm{add}} \le 0.17$ gives $\varepsilon_{\mathrm{dip}}(h) \le \frac{0.17}{2} = 0.085 < 0.11363 < w_{\min}(2) \le w_{\min}(h)$ for all $h \ge 2$.
\end{enumerate}
\end{remark}

\subsubsection{Section~\ref{sec:ch3} (Chapter~\ref{sec:ch2})}

\paragraph{Proof of Theorem~\ref{thm:3-5-redundant}.}
For (1), set $v := \sum_{j=1}^k v_j$ and $\bar{v} := \frac{1}{k}v$, so $\sum_{j=1}^k (v_j - \bar{v}) = v - k(\frac{1}{k}v) = 0$. Expanding $v_j = \bar{v} + (v_j - \bar{v})$ and summing $\|v_j\|^2 = \|\bar{v}\|^2 + 2\langle\bar{v}, v_j - \bar{v}\rangle + \|v_j - \bar{v}\|^2$ cancels the cross sum $2\langle\bar{v}, \sum_j(v_j - \bar{v})\rangle = 0$ and yields $\sum_{j=1}^k \|v_j\|^2 = k\|\bar{v}\|^2 + D = \frac{1}{k}\|v\|^2 + D$ with $D := \sum_{j=1}^k \|v_j - \bar{v}\|^2 \ge 0$, where $D = 0 \iff \|v_j - \bar{v}\| = 0\ \forall j \iff v_j = \bar{v}\ \forall j$. For (2), $v_j^+ = v_j - \eta g_v$ sums to $v^+ = v - k\eta g_v$ and $\bar{v}^+ = \bar{v} - \eta g_v$, so $v_j^+ - \bar{v}^+ = v_j - \bar{v}$ for every $j$, yielding $D^+ = D$ identically and $\Delta\tau^+ = D^+/\|v^+\|^2 = \Delta\tau\cdot\|v\|^2/\|v - k\eta g_v\|^2$ ($v, v^+ \neq 0$). \hfill$\blacksquare$

\paragraph{Proof of Proposition~\ref{prop:ch8-tension-split-uncertainty} and Example~\ref{ex:ch8-dipole-witnesses}.}
Clearly $\sum_{j=1}^k \Delta w_j = \sum_{j=1}^k (w_j - \bar{w}) = 0$, and $\sum_{j=1}^k a_j = 1$ gives $f_\theta(z) - f_{\mathrm{coarse}}(z) = v_{\mathrm{out}}\sum_{j=1}^k a_j\bigl(\sigma(\langle w_j, z\rangle) - \sigma(\langle \bar{w}, z\rangle)\bigr)$. By the elementary inequality $(Y_i - f_{\mathrm{coarse}}(x_i))^2 \le 2(f_\theta(x_i) - Y_i)^2 + 2(f_\theta(x_i) - f_{\mathrm{coarse}}(x_i))^2$ (since $(2f_\theta(x_i) - Y_i - f_{\mathrm{coarse}}(x_i))^2 \ge 0$), weighting by $p_i \ge 0$ and combining the separation and fit bounds yields
\[
  \tfrac{1}{4}\eta_{\mathrm{high}}^2
  \;=\; \tfrac{1}{2}\eta_{\mathrm{high}}^2 - \bigl(\tfrac{1}{2}\eta_{\mathrm{high}}\bigr)^2
  \;\le\; \sum_{i=1}^N p_i\bigl(f_\theta(x_i) - f_{\mathrm{coarse}}(x_i)\bigr)^2.
\]
For~(1), $L_\sigma$-Lipschitzness of $\sigma$ and Cauchy--Schwarz yield $|\sigma(\langle w_j, z\rangle) - \sigma(\langle \bar{w}, z\rangle)| \le L_\sigma|\langle \Delta w_j, z\rangle| \le L_\sigma\|z\|\|\Delta w_j\|$; applying Cauchy--Schwarz across $j = 1, \dots, k$ gives $\bigl(f_\theta(z) - f_{\mathrm{coarse}}(z)\bigr)^2 \le L_\sigma^2 v_{\mathrm{out}}^2 \|z\|^2\,\tau_k(a)\sum_{j=1}^k \|\Delta w_j\|^2$ ($\forall\, z \in X$). Averaging against $p$ under $\sum_{i=1}^N p_i\|x_i\|^2 \le R^2$ ($R > 0$) and combining with the $\frac{1}{4}\eta_{\mathrm{high}}^2$ floor yields $\tau_k(a)\sum_{j=1}^k \|\Delta w_j\|^2 \ge \frac{\eta_{\mathrm{high}}^2}{4 L_\sigma^2 v_{\mathrm{out}}^2 R^2} > 0$, forcing $\sum_{j=1}^k \|\Delta w_j\|^2 > 0$.

For~(2), split $a_j = (a_j - \frac{1}{k}) + \frac{1}{k}$ to write $f_\theta(z) - f_{\mathrm{coarse}}(z) = u(z) + s(z)$ with $S := \sum_{j=1}^k \|\Delta w_j\|^2$. Using $\sum_{j=1}^k(a_j - \frac{1}{k})^2 = \tau_k(a) - \frac{1}{k} = \Delta\tau_k(a)$, Cauchy--Schwarz and $L_\sigma$-Lipschitzness yield the asymmetric dipole bound $u(z)^2 \le L_\sigma^2 v_{\mathrm{out}}^2 \|z\|^2\,\Delta\tau_k(a)\,S$ for every $z \in X$. For~(2a), whenever $s(x_i) = 0$ for all $i \in [N]$ (holding at all scales whenever antipodal pairs satisfy $\Delta_{h_j}^{(2)}\sigma(z_0 - h_j) = 0$), $\frac{1}{4}\eta_{\mathrm{high}}^2 \le \sum_{i=1}^N p_i u(x_i)^2 \le L_\sigma^2 v_{\mathrm{out}}^2 R^2\,\Delta\tau_k(a)\,S$ under $\sum_{i=1}^N p_i \|x_i\|^2 \le R^2$ alone, forcing $\Delta\tau_k(a) > 0$ and $\Delta\tau_k(a)\,S \ge \frac{\eta_{\mathrm{high}}^2}{4 L_\sigma^2 v_{\mathrm{out}}^2 R^2}$. For~(2b), set $z_0 := \langle \bar{w}, z\rangle$ and $h_j := \langle \Delta w_j, z\rangle$; on each antipodal pair $(j, j') = (2m-1, 2m)$ ($1 \le m \le \lfloor k/2\rfloor$), $\Delta w_{j'} = -\Delta w_j$ gives $h_{j'} = -h_j$ and the exact second-difference identity
\[
  \bigl(\sigma(z_0 + h_j) - \sigma(z_0)\bigr) + \bigl(\sigma(z_0 - h_j) - \sigma(z_0)\bigr)
  \;=\; \Delta_{h_j}^{(2)}\sigma(z_0 - h_j).
\]
Applying $|\Delta_\delta^{(2)}\sigma(z_0 - \delta)| \le \kappa_2 \delta^2$, $h_j^2 = h_{j'}^2$, and Cauchy--Schwarz $h_j^2 \le \|z\|^2\|\Delta w_j\|^2$ yields $|\Delta_{h_j}^{(2)}\sigma(z_0 - h_j)| \le \kappa_2 h_j^2 = \frac{1}{2}\kappa_2(h_j^2 + h_{j'}^2) \le \frac{1}{2}\kappa_2\|z\|^2(\|\Delta w_j\|^2 + \|\Delta w_{j'}\|^2)$, while for odd $k$ the unpaired term $\Delta w_k = 0$ contributes $0 = \frac{1}{2}\kappa_2\|z\|^2\|\Delta w_k\|^2$. Summing over all pairs (and $k$ if odd) and multiplying by $|v_{\mathrm{out}}|/k$ gives $|s(z)| \le \frac{|v_{\mathrm{out}}|\,\kappa_2}{2k}\|z\|^2 S$ with zero differentiability or first-jet slope map. (In particular, for $\sigma = \tanh$, hyperbolic addition gives $\Delta_\delta^{(2)}\tanh(z_0 - \delta) = \frac{-2\sinh^2(\delta)\tanh(z_0)}{\cosh(z_0+\delta)\cosh(z_0-\delta)} = \frac{-2\sinh^2(\delta)\tanh(z_0)}{\cosh^2 z_0 + \sinh^2\delta}$; since $\cosh^2 z_0 \ge 1$ gives $\cosh^2 z_0 + \sinh^2\delta \ge 1 + \sinh^2\delta = \cosh^2\delta$ and $|\tanh z_0| < 1$, we obtain $|\Delta_\delta^{(2)}\tanh(z_0 - \delta)| \le 2\tanh^2\delta \le 2\delta^2$ globally for all $z_0, \delta \in \mathbb{R}$ via $1$-Lipschitzness of $\tanh$ with $\tanh 0 = 0$.) Writing $\|g\|_{L^2(p)} := (\sum_{i=1}^N p_i g_i^2)^{1/2}$ ($p_i \ge 0$, $\sum_{i=1}^N p_i = 1$, $\|x_i\| \le R$), Cauchy--Schwarz gives the finite-sum triangle inequality $\|A\|_{L^2(p)} \le \|u + s\|_{L^2(p)} + \|B\|_{L^2(p)} \le \|u\|_{L^2(p)} + \|s\|_{L^2(p)} + \|B\|_{L^2(p)}$ for $A_i := Y_i - f_{\mathrm{coarse}}(x_i)$ and $B_i := Y_i - f_\theta(x_i)$, whence
\[
  \tfrac{1}{2}\eta_{\mathrm{high}}
  \;\le\; \|A\|_{L^2(p)} - \|B\|_{L^2(p)}
  \;\le\; \|u\|_{L^2(p)} + \|s\|_{L^2(p)}
  \;\le\; L_\sigma |v_{\mathrm{out}}| R\sqrt{\Delta\tau_k(a)\,S} + \frac{|v_{\mathrm{out}}|\,\kappa_2 R^2}{2k}\,S
\]
globally for every $S \ge 0$. Since $u_0 + s_0 \ge \frac{1}{2}\eta_{\mathrm{high}}$ ($u_0, s_0 \ge 0$) implies $\max(u_0, s_0) \ge \frac{1}{4}\eta_{\mathrm{high}}$, squaring and dividing by $L_\sigma^2 v_{\mathrm{out}}^2 R^2 > 0$ yields the $1/16$ maximum bound (and both corollaries: $\frac{|v_{\mathrm{out}}|\kappa_2 R^2}{2k}S \le \frac{1}{4}\eta_{\mathrm{high}} \implies \Delta\tau_k(a)\,S \ge \frac{\eta_{\mathrm{high}}^2}{16 L_\sigma^2 v_{\mathrm{out}}^2 R^2}$ with $\Delta\tau_k(a) > 0$, while $\Delta\tau_k(a) = 0$ with $\kappa_2 > 0$ forces $S \ge \frac{k\,\eta_{\mathrm{high}}}{|v_{\mathrm{out}}|\kappa_2 R^2}$).

For Example~\ref{ex:ch8-dipole-witnesses}, take $k = 2$, $a = (\frac{1}{2}+\alpha, \frac{1}{2}-\alpha)$, $w = (\delta, -\delta)$ ($\delta > 0$), $x = (-1, 1)$, $p = (\frac{1}{2}, \frac{1}{2})$, and $Y(x_i) = \eta_{\mathrm{high}} x_i$, so $a_1 + a_2 = 1$, $\bar{w} = 0$, $\Delta\tau_2(a) = 2\alpha^2$, $w_1^2 + w_2^2 = 2\delta^2$, and $\Delta\tau_2(a)(w_1^2 + w_2^2) = 4\alpha^2\delta^2$. For any odd $\sigma \in \JMk{2}$ with $\sigma(\delta) > 0$, $\sigma(0) = 0$ and $\Delta_\delta^{(2)}\sigma(-\delta) = \sigma(\delta) + \sigma(-\delta) = 0$ silence $f_{\mathrm{coarse}} \equiv 0$ and $s(x_i) \equiv 0$ at every finite $\delta > 0$; setting $\alpha := \frac{\eta_{\mathrm{high}}}{4 v_{\mathrm{out}}\sigma(\delta)}$ yields $f_\theta(x_i) = 2\alpha v_{\mathrm{out}}\sigma(\delta) x_i = \frac{1}{2}\eta_{\mathrm{high}} x_i$ (separation $\eta_{\mathrm{high}}^2$, boundary fit $(\eta_{\mathrm{high}}/2)^2$) and $4\alpha^2\delta^2 = \frac{\eta_{\mathrm{high}}^2}{4 v_{\mathrm{out}}^2}(\delta/\sigma(\delta))^2$ with zero split-tube restriction. For $\sigma = \tanh$, $1$-Lipschitzness gives $0 < \tanh\delta \le \delta$ for all $\delta > 0$, while $e^{2\delta} \ge 1 + 2\delta$ gives $\tanh\delta = 1 - \frac{2}{e^{2\delta} + 1} \ge \frac{\delta}{1 + \delta}$; hence $1 \le \frac{\delta}{\tanh\delta} \le 1 + \delta$ for all $\delta > 0$ (giving $\Delta\tau_2(a)(w_1^2 + w_2^2) \ge \frac{\eta_{\mathrm{high}}^2}{4 v_{\mathrm{out}}^2}$ for all $\delta > 0$, and lying in $[\frac{1}{4}, \frac{9}{16}]\frac{\eta_{\mathrm{high}}^2}{v_{\mathrm{out}}^2} \subset [\frac{1}{4}, 1]\frac{\eta_{\mathrm{high}}^2}{v_{\mathrm{out}}^2}$ on $(0, \frac{1}{2}]$ without power series). Finally, for kinked $\sigma = \mathrm{ReLU} \in \JMk{3}$ ($v_{\mathrm{out}} > 0$) at $\bar{w} = 0$ ($\Delta_\delta^{(2)}\mathrm{ReLU}(-\delta) = \delta \neq 0$), $\alpha = 1$ and $\delta = \frac{3\eta_{\mathrm{high}}}{5 v_{\mathrm{out}}}$ give $f_{\mathrm{coarse}} \equiv 0$, $f_\theta(1) = \frac{9}{10}\eta_{\mathrm{high}}$, $f_\theta(-1) = -\frac{3}{10}\eta_{\mathrm{high}}$, average squared error $\frac{1}{2}(\frac{1}{100} + \frac{49}{100})\eta_{\mathrm{high}}^2 = (\eta_{\mathrm{high}}/2)^2$, and $4\delta^2 = \frac{36}{25}\frac{\eta_{\mathrm{high}}^2}{v_{\mathrm{out}}^2}$. \hfill$\blacksquare$

\begin{remark}[Principle~2 smooth-slice carrier proof for unpaired packets]
For general unpaired $k$-packet splits under Remark~\ref{rem:ch8-principle2-unpaired}, assuming a first-jet slope map $d_\sigma : \mathbb{R} \to \mathbb{R}$ with $|\sigma(z_0 + \delta) - \sigma(z_0) - d_\sigma(z_0)\delta| \le \frac{1}{2}L_\sigma'\delta^2$ ($\forall\,z_0, \delta \in \mathbb{R}$), the centroid condition $\sum_{j=1}^k \Delta w_j = 0$ cancels $\sum_{j=1}^k d_\sigma(\langle \bar{w}, z\rangle)\langle \Delta w_j, z\rangle = 0$ identically, and $|\langle \Delta w_j, z\rangle|^2 \le \|z\|^2\|\Delta w_j\|^2$ yields $|s(z)| \le \frac{|v_{\mathrm{out}}|L_\sigma'}{2k}\|z\|^2 S$ without differentiability of $\sigma$. Applying the same finite-sum $L^2(p)$ triangle inequality and $\max(u_0, s_0) \ge \frac{1}{4}\eta_{\mathrm{high}}$ step gives the identical $1/16$ dichotomy and both corollaries with $L_\sigma'$ replacing $\kappa_2$.
\end{remark}

\subsubsection{Chapter~\ref{sec:data-scaling}}

\paragraph{Proof of Theorems~\ref{thm:10-4-dag} and~\ref{thm:10-5-bundling}.}
For Theorem~\ref{thm:10-4-dag}, self-adjointness with $0 \preceq L_{\mathrm{conf}} \preceq \varepsilon I$ and $L_{\mathrm{conf}} P_0 = 0$ gives $P_0 L_{\mathrm{conf}} = 0$ and hence $0 \le \mathcal{E}_{\mathrm{conf}}(u) = \langle (I - P_0)u, L_{\mathrm{conf}}(I - P_0)u \rangle \le \varepsilon\|u - P_0 u\|^2 \le \varepsilon\|u\|^2$. Any $u \in \mathrm{ran}(\mathcal{Q}_r)$ obeys $\mathcal{Q}_{r'} u = 0$ ($r' \neq r$) and $\mathcal{E}_{\mathrm{tree}}(u) = \lambda_r\|u\|^2$, proving~(1)--(2). For~(3), take $1 \le r < R$ ($R \ge 2$) with non-trivial shells $\mathrm{ran}(\mathcal{Q}_r) \neq \{0\}$, $\mathrm{ran}(\mathcal{Q}_{r+1}) \neq \{0\}$ and $\varepsilon \ge \lambda_{r+1} - \lambda_r$: the self-adjoint operator $L_{\mathrm{conf}} = \varepsilon \mathcal{Q}_r$ obeys $0 \preceq L_{\mathrm{conf}} \preceq \varepsilon I$ and $L_{\mathrm{conf}} P_0 = \varepsilon \mathcal{Q}_r \mathcal{Q}_0 = 0$ (since $r \ge 1$), gives $\mathcal{E}_{\mathrm{DAG}}(u) = (\lambda_r + \varepsilon)\|u\|^2 \ge \lambda_{r+1}\|u\|^2$ on $\mathrm{ran}(\mathcal{Q}_r)$, and keeps $\mathcal{E}_{\mathrm{DAG}}(w) = \lambda_{r+1}\|w\|^2$ on $\mathrm{ran}(\mathcal{Q}_{r+1})$. For Theorem~\ref{thm:10-5-bundling}(1), since $Q_y$ is an orthogonal projection and $L_{\mathrm{DAG}} \succeq 0$ is self-adjoint, $L_y := Q_y L_{\mathrm{DAG}} Q_y$ is self-adjoint and positive semidefinite; every $u \in V_y$ satisfies $Q_y u = u$, yielding $\mathcal{E}_{|_{V_y}}(u) = \langle u, Q_y L_{\mathrm{DAG}} Q_y u \rangle = \langle u, L_{\mathrm{DAG}} u \rangle = \mathcal{E}_{\mathrm{DAG}}(u)$, while every $w \in V_y^\perp$ satisfies $Q_y w = 0$, giving $L_y w = 0$ (coinciding on $V_y$ with $E_\gamma(u) = \mathcal{E}_{\mathrm{DAG}}(u) + \gamma\|(I - Q_y)u\|^2$ at every finite $\gamma \ge 0$). For~(2), if $0 \le r_0 < R$ and $V_y \le V_{r_0}$ ($y \in V_y$), $\mathcal{Q}_r y = 0$ ($\forall r > r_0$) gives $\mathcal{E}_{\mathrm{tree}}(y) = \sum_{r=1}^{r_0} \lambda_r\|\mathcal{Q}_r y\|^2 \le \lambda_{r_0}\|y - P_0 y\|^2$, and adding $\mathcal{E}_{\mathrm{conf}}(y) \le \varepsilon\|y - P_0 y\|^2$ from Definition~\ref{def:tree-like-data-dag}\textup{(2)} yields $\mathcal{E}_{\mathrm{DAG}}(y) \le (\lambda_{r_0} + \varepsilon)\|y - P_0 y\|^2$. For~(3), any $0 \le r_0 < r_1 \le R$ with $\|\mathcal{Q}_{r_1} y\|^2 \ge \delta > 0$ gives $\mathcal{E}_{\mathrm{DAG}}(y) \ge \mathcal{E}_{\mathrm{tree}}(y) \ge \lambda_{r_1}\|\mathcal{Q}_{r_1} y\|^2 \ge \lambda_{r_1}\delta > \lambda_{r_0}\delta$ ($y \notin V_{r_0}$). \hfill$\blacksquare$

%% file: chapters/appendix_a_proofs/s03a_supporting_lemmas_parts3_4.tex
\subsection{Supporting Technical Lemmas for Parts~III--IV}
\label{app:supporting-lemmas}

This section opens with the proof of the four-item Rational Ordered-Field Schur Calculus (Lemma~\ref{lem:app-rational-schur-calculus} in Section~\ref{sec:matrix-amgm-cones}) used across Parts~III--IV, followed by the $10$ supporting technical lemmas (with three companion definitions) backing Part~III (Discrete Ratchet Flow and Schur Coercivity; Lemmas~\ref{thm:ch10-schur-active-coercivity}--\ref{prop:ch10-universal-twojet-and-primal-dual}) and Part~IV (Permeability, RMSNorm Conditioning, and Space--Time Coherent Closure; Lemmas~\ref{thm:hinge-permeability-ratio}--\ref{thm:ch10-zero-tube-lono-discharge}). All self-contained proofs of the $10$ supporting lemmas appear immediately afterward in Sections~\ref{app:ratchet-flow-proofs}--\ref{app:antilazy-ratchet-metric} of this appendix.

\paragraph{Proof of Lemma~\ref{lem:app-rational-schur-calculus} (Rational Ordered-Field Schur Calculus).}
First note that for any $A \succ 0$, every leading submatrix $A_{[1:k]}$ satisfies $A_{[1:k]} \succ 0$ (zero-padding preserves positive quadratic forms), so rational Gauss elimination peels off $S_k(A) = A_{kk} - b_k^\top A_{[1:k-1]}^{-1} b_k = \min_{u \in \mathbb{F}^{k-1}}(u^\top, 1)A_{[1:k]}(u^\top, 1)^\top > 0$ (attained at $u_* = -A_{[1:k-1]}^{-1} b_k$ by completing the square), giving $A = L_0 D L_0^\top$ with $L_0$ unit lower-triangular, $D = \mathrm{diag}(S_1(A), \dots, S_r(A))$, $\det A = \prod_{k=1}^r S_k(A)$, and $A_{kk} \ge S_k(A) > 0$ (evaluating at $u = 0$). In particular, $A \succeq B \succ 0$ implies $S_k(A) \ge S_k(B) > 0$ for every $k$ and hence $\det A \ge \det B$.

\textup{(1)}~If $A, B \succ 0$, write $A = L_0 D L_0^\top$ and set $\widetilde{B} := L_0^\top B L_0 \succ 0$; then $\det\widetilde{B} = \det B$, $\widetilde{B}_{kk} \ge S_k(\widetilde{B}) > 0$, and $\tr(AB) = \tr(D\widetilde{B}) = \sum_{k=1}^r S_k(A)\,\widetilde{B}_{kk} \ge \sum_{k=1}^r S_k(A)\,S_k(\widetilde{B})$. Applying the rational $r$-term polynomial AM--GM inequality $(\sum_{k=1}^r x_k)^r \ge r^r\prod_{k=1}^r x_k$ to $x_k := S_k(A)\,S_k(\widetilde{B}) > 0$ yields $(\tr(AB))^r \ge r^r\det A\,\det B$. If $\det A\,\det B = 0$, observe that if all diagonal entries of a PSD matrix $M$ vanish then $\pm 2 M_{ij} = (e_i \pm e_j)^\top M(e_i \pm e_j) \ge 0$ forces $M = 0$, so every nonzero PSD matrix has a strictly positive diagonal entry; pivoted rational elimination therefore writes $A = P L_0 D L_0^\top P^\top$ with $D = \mathrm{diag}(d_1, \dots, d_r)$, $d_k \ge 0$, whence $\widetilde{B} := L_0^\top P^\top B P L_0 \succeq 0$ gives $\tr(AB) = \sum_{k=1}^r d_k\widetilde{B}_{kk} \ge 0$ and $(\tr(AB))^r \ge 0 = r^r\det A\,\det B$.

\textup{(2)}~For $0 \prec G \preceq I_r$ and any nonzero $w \in \mathbb{F}^r$, extend $w$ to a basis of $\mathbb{F}^r$ and run unnormalized rational Gram--Schmidt to produce $U = [u_1, \dots, u_r] \in \mathrm{GL}_r(\mathbb{F})$ with $u_1 = w$ and $U^\top U = \mathrm{diag}(d_1, \dots, d_r)$ ($d_k := \|u_k\|_2^2 > 0$). Setting $\widetilde{G} := U^\top G U \succ 0$ gives $S_1(\widetilde{G}) = w^\top G w$ and $0 < S_k(\widetilde{G}) \le \widetilde{G}_{kk} = u_k^\top G u_k \le d_k$ for $k \ge 2$, so $(\prod_{k=1}^r d_k)\det G = \det\widetilde{G} = \prod_{k=1}^r S_k(\widetilde{G}) \le (w^\top G w)\prod_{k=2}^r d_k$; cancelling $\prod_{k=2}^r d_k > 0$ gives $w^\top G w \ge (\det G)\|w\|_2^2$ (trivial at $w = 0$). For any $M \succ 0$, writing $M = L_0 D L_0^\top = \sum_{k=1}^r S_k(M)\,\ell_{0,k}\ell_{0,k}^\top$ (columns $\ell_{0,k}$ of $L_0$) and applying Cauchy--Schwarz gives $v^\top M v = \sum_{k=1}^r S_k(M)(\ell_{0,k}^\top v)^2 \le (\sum_{k=1}^r S_k(M)\|\ell_{0,k}\|_2^2)\|v\|_2^2 = (\tr M)\|v\|_2^2$, so $G := (\tr M)^{-1} M$ satisfies $0 \prec G \preceq I_r$ ($\tr M > 0$); the first inequality yields $(\tr M)^{-1} M \succeq (\tr M)^{-r}(\det M)\,I_r$, i.e.\ $M \succeq \frac{\det M}{(\tr M)^{r-1}}\,I_r$.

\textup{(3)}~Set $\Pi_H := H G_H^{-1} H^\top$ and $P := V^\top \Pi_H V \in \Sym^r(\mathbb{F})$. Symmetry and idempotence $\Pi_H^2 = \Pi_H$ yield $P \succeq 0$ and $G_V - P = V^\top(I_m - \Pi_H)^2 V \succeq 0$, so $0 \preceq P \preceq G_V$. If $\det G_V = 0$ or $\det(V^\top H) = 0$, then $\rho_{\mathrm{align}}(V, H) = 0$ and $P \succeq 0$ is immediate. Otherwise $G_V \succ 0$ and $\det P = (\det(V^\top H))^2 / \det G_H = \rho_{\mathrm{align}}(V, H)\det G_V > 0$, so $P \succ 0$. For any nonzero $w \in \mathbb{F}^r$, extend $w$ to a basis and run unnormalized $G_V$-orthogonal Gram--Schmidt to obtain $U = [u_1, \dots, u_r] \in \mathrm{GL}_r(\mathbb{F})$ with $u_1 = w$ and $U^\top G_V U = \mathrm{diag}(d_1, \dots, d_r)$ ($d_k := u_k^\top G_V u_k > 0$). Setting $\widetilde{P} := U^\top P U \succ 0$ gives $S_1(\widetilde{P}) = w^\top P w$ and $0 < S_k(\widetilde{P}) \le \widetilde{P}_{kk} = u_k^\top P u_k \le u_k^\top G_V u_k = d_k$ for $k \ge 2$, whence $\rho_{\mathrm{align}}(V, H)\prod_{k=1}^r d_k = (\det U)^2\det P = \det\widetilde{P} \le (w^\top P w)\prod_{k=2}^r d_k$; cancelling $\prod_{k=2}^r d_k > 0$ gives $w^\top P w \ge \rho_{\mathrm{align}}(V, H)\,(w^\top G_V w)$ (trivial at $w = 0$).

\textup{(4)}~Since $S^\top = S$ and $K^\top = -K$, expanding $(S - K)S^{-1}(S + K) = S + K - K - K S^{-1} K = S + K^\top S^{-1} K$ gives the identity; because $S^{-1} \succ 0$ ($v^\top S^{-1} v = (S^{-1} v)^\top S(S^{-1} v) > 0$ for $v \neq 0$), we have $u^\top K^\top S^{-1} K u = (K u)^\top S^{-1}(K u) \ge 0$, so $(S + K)^\top S^{-1}(S + K) \succeq S \succ 0$. Monotonicity of sequential Schur heights then yields $(\det(S + K))^2 / \det S = \det((S + K)^\top S^{-1}(S + K)) \ge \det S$, hence $(\det(S + K))^2 \ge (\det S)^2$. Finally, $\mathcal{L}_S(K)^\top = K^\top S + S K^\top = -(SK + KS)$ shows $\mathcal{L}_S$ maps $\Skew(r)$ into itself. If $\mathcal{L}_S(K) = 0$, then using $K^\top K = -K^2 = K K^\top$ and trace cyclicity $\tr(K^\top K S) = \tr(K K^\top S) = \tr(K^\top S K)$ together with $S = L_0 D L_0^\top$ gives $0 = \tr(K^\top(SK + KS)) = 2\,\tr(K^\top S K) = 2\sum_{k=1}^r S_k(S)\,\|e_k^\top L_0^\top K\|_2^2$. Since $\operatorname{char}(\mathbb{F}) = 0$ and $S_k(S) > 0$, this forces $L_0^\top K = 0$ and hence $K = 0$. As $\dim_{\mathbb{F}}\Skew(r) = \binom{r}{2} < \infty$, $\mathcal{L}_S$ is bijective. \hfill$\blacksquare$

\subsubsection{Supporting Lemmas for Part~III: Ratchet Flow Algebra, Gram Contrast, and Tensor Splits}
\label{app:supporting-lemmas-part3}

% --- Boundary: Part III pure algebra vs. Part IV network-instantiation lemmas ---
\paragraph{Boundary: Part~III Algebra vs.\ Part~IV Network Instantiations.}
Within this subsection, the abstract step Lemma~\ref{prop:ch10-energy-ceiling-and-dissipation} is an architecture-independent finite-dimensional result for Part~III (with Lemma~\ref{thm:ch10-schur-active-coercivity}\textup{(1)} pure block-Borel algebra and part~\textup{(2)} bridging to $N$-sample active-shell coercivity). By contrast, Definition~\ref{def:ch14-quotient-dual-frame} (referencing Part~IV's Definition~\ref{def:ch14-outlier-secant-div}), Lemma~\ref{prop:ch10-contrast-dichotomy}, Definition~\ref{def:ch14-secant-bivector}, and Lemma~\ref{prop:ch10-universal-twojet-and-primal-dual} instantiate Part~III algebra onto jet-mother activations and multilayer networks in Part~IV (Chapters~\ref{sec:hinge-optimize}--\ref{sec:antilazy-ratchet-metric}); all labels remain unchanged.

\begin{definition}[Quotient Dual Mother-Wavelet Frame]
\label{def:ch14-quotient-dual-frame}
For ambient width $m \ge 1$ and contrast rank $r \ge 1$, retain the quotient dual mother-wavelet frame $\widetilde{V}^{(k)}_{j, a} := \Delta_h^{(k)}\sigma(u_j)\,V_{j, a}$ of Definition~\ref{def:ch14-outlier-secant-div}\textup{(1)}.
\end{definition}

\begin{lemma}[Block-Borel Schur Annihilation and Coercivity]
\label{thm:ch10-schur-active-coercivity}
Let $[C_1, C_2] \in \mathbb{R}^{m \times (r_1 + r_2)}$ carry coarse Gram block $G_{11} := C_1^\top C_1 \succ 0$, orthogonal Schur complement $C_{2\perp 1} := C_2 - C_1 G_{11}^{-1} C_1^\top C_2$, and fine Schur metric $G_{2|1} := C_{2\perp 1}^\top C_{2\perp 1}$, and let $H \in \mathbb{R}^{N \times m}$ ($N \ge 1$) be an $N$-sample matrix paired against an isometric active shell $U \in \mathbb{R}^{N \times r_{\mathrm{task}}}$ ($U^\top U = I_{r_{\mathrm{task}}}$). Then:
\leavevmode
\begin{enumerate}[label=\textup{(\arabic*)},leftmargin=2.2em,itemsep=2pt]
  \item \emph{Block-$(r_1, r_2)$ Borel--Schur shear annihilation:} Under any block-triangular update $C'_1 = C_1 A_1$ ($\det A_1 \neq 0$) and $C'_2 = C_1 S + C_2 A_2$, the fine Schur metric evolves as $G'_{2|1} = A_2^\top G_{2|1} A_2$ with zero dependence on the coarse-to-fine shear matrix $S$, while $\det\bigl([C'_1, C'_2]^\top [C'_1, C'_2]\bigr) = \det G'_{11}\,\det G'_{2|1}$.
  \item \emph{$N$-free active-shell coercivity ($r_{\mathrm{task}} \le m < N$) and under-capacity stall:} For any $R \in \mathbb{R}^{N \times C}$ ($C \ge 1$), if $m < N$ then $\det(H H^\top) = 0$; nevertheless, under active coercivity $U^\top H H^\top U \succeq \mu_{\mathrm{act}} I_{r_{\mathrm{task}}} \succ 0$, leak cap $\|(I - U U^\top)H\|_{\mathrm{op}} \le \delta_{\mathrm{leak}}$ ($\delta_{\mathrm{leak}} \ge 0$), residual floor $\|(I - U U^\top)R\|_F^2 \le \varepsilon_{\mathrm{tail}} < \varepsilon_{\mathrm{res}} \le \|R\|_F^2$ with $\delta_{\mathrm{leak}}^2\varepsilon_{\mathrm{tail}} \le \theta_{\mathrm{leak}}^2\mu_{\mathrm{act}}(\varepsilon_{\mathrm{res}} - \varepsilon_{\mathrm{tail}})$ ($0 \le \theta_{\mathrm{leak}} < 1$), and $\|H\|_{\mathrm{op}} \le \Lambda_{\mathrm{op}}$ ($L_{\mathrm{breg}} \ge 0$, $\eta > 0$, $\eta L_{\mathrm{breg}}\Lambda_{\mathrm{op}}^2 \le 1$), one has $c_{\mathrm{act}} := (1 - \theta_{\mathrm{leak}})^2\mu_{\mathrm{act}}(\varepsilon_{\mathrm{res}} - \varepsilon_{\mathrm{tail}}) \le \|H^\top R\|_F^2$ and any Bregman-smooth step $\mathcal{L}^+ \le \mathcal{L} - \eta\langle R, H H^\top R\rangle_F + \frac{L_{\mathrm{breg}}}{2}\eta^2\|H H^\top R\|_F^2$ achieves $\mathcal{L}^+ \le \mathcal{L} - \frac{\eta}{2}c_{\mathrm{act}}$ (reaching $\|R(t)\|_F^2 < \varepsilon_{\mathrm{res}}$ within $T > 2\mathcal{L}_0/(\eta c_{\mathrm{act}})$ steps when $\mathcal{L}_t \ge 0$). Conversely, if $m < r_{\mathrm{task}}$ ($\varepsilon_{\mathrm{res}} > 0$), there exists $R = U V_0$ with $\|R\|_F^2 = \varepsilon_{\mathrm{res}}$, $(I - U U^\top)R = 0$, and $H^\top R = 0$.
\end{enumerate}
\end{lemma}

\paragraph{Worked $(r_C, r_F) = (2, 1)$ block-Schur plug-in check (Lemma~\ref{lem:ch10-block-schur-transfer}\textup{(2)}).}
Take $G_1 = I_3$, $A_{CC} = \mathrm{diag}(2, 3)$, $A_{FF} = [5]$, $L_{FC} = [3, 4]$, and $E = A\,\mathrm{diag}(-\tfrac{1}{5}, \tfrac{1}{5}, -\tfrac{1}{5})\,A^\top$, so that $A = \bigl(\begin{smallmatrix} 2 & 0 & 0 \\ 0 & 3 & 0 \\ 3 & 4 & 5 \end{smallmatrix}\bigr)$, $\bar{G} = A A^\top$, and $|u^\top E u| \le \varepsilon\,u^\top \bar{G} u$ with $\varepsilon = \tfrac{1}{5}$ (and $E_{11} = -\tfrac{4}{5} \neq 0$). Since $A_{CC} A_{CC}^\top = \mathrm{diag}(4, 9) \succeq_{\mathrm{rel}} 4 I_2$ ($\rho_C = 4$) and $A_{FF} S_F(I_3) A_{FF}^\top = [25]$ ($\rho_F = 25$), Lemma~\ref{lem:ch10-block-schur-transfer}\textup{(2)} yields guaranteed gains $\bigl(\rho_C(1 - \varepsilon),\, \rho_F(1 - \varepsilon)\bigr) = (\tfrac{16}{5}, 20)$, and directly evaluating $G_2 = A\,\mathrm{diag}(\tfrac{4}{5}, \tfrac{6}{5}, \tfrac{4}{5})\,A^\top$ confirms $G_{2,CC} = \mathrm{diag}(\tfrac{16}{5}, \tfrac{54}{5}) \succeq_{\mathrm{rel}} \tfrac{16}{5} I_2$, $S_F(G_2) = \tfrac{4}{5}\cdot 5^2 = 20$ (independent of $L_{FC}$), and
\[
  \det G_2 \;=\; (\det A)^2 \cdot \tfrac{4}{5}\cdot\tfrac{6}{5}\cdot\tfrac{4}{5} \;=\; 900 \cdot \tfrac{96}{125} \;=\; \tfrac{3456}{5} \;\ge\; \bigl(\tfrac{16}{5}\bigr)^2 \cdot 20 \;=\; \tfrac{1024}{5},
\]
matching the witness recorded in Section~\ref{app:ratchet-flow-proofs}.

\begin{lemma}[Three-Class Contrast and Sibling Polarization]
\label{prop:ch10-contrast-dichotomy}
In three-class softmax classification ($C = 3$), let $e_{\mathrm{cm}} := \frac{1}{\sqrt{3}}(1, 1, 1)^\top$, $e_{\mathrm{coarse}} := \frac{1}{\sqrt{6}}(2, -1, -1)^\top$, and $e_{\mathrm{fine}} := \frac{1}{\sqrt{2}}(0, 1, -1)^\top$ be the orthonormal contrast basis of $\mathbb{R}^3$, and write $v_{\mathrm{cm}}(W_{L+1}) := W_{L+1}^\top e_{\mathrm{cm}}$ for the readout common mode. Then:
\leavevmode
\begin{enumerate}[label=\textup{(\arabic*)},leftmargin=2.2em,itemsep=2pt]
  \item \emph{Strict softmax-nullspace invariance:} For any readout update $W_{L+1}^+ = W_{L+1} + \eta\, r h^\top$ driven by a zero-sum residual $\sum_{c=0}^2 r_c = 0$ (satisfied identically by every softmax cross-entropy residual $r = e_y - \mathrm{softmax}(f)$), $v_{\mathrm{cm}}(W_{L+1}^+) = v_{\mathrm{cm}}(W_{L+1})$.
  \item \emph{Exact sibling polarization decoupling:} At every layer $\ell \in \{0, \dots, L\}$, for any sibling feature pair $h_1, h_2$ and sensitivities $p_1, p_2$, setting $q_\pm := \frac{p_1 \pm p_2}{\sqrt{2}}$ and $u_\pm := \frac{h_1 \pm h_2}{\sqrt{2}}$ gives $p_1 h_1^\top + p_2 h_2^\top = q_+ u_+^\top + q_- u_-^\top$ with zero cross-terms.
  \item \emph{Exact Phase-$0$ unit readout alignment:} At uniform softmax probabilities $p = (\frac{1}{3}, \frac{1}{3}, \frac{1}{3})^\top$, the class-summed readout gradient $\sum_{a=0}^2 (e_a - p) h_L(x_a)^\top$ projects onto $e_{\mathrm{coarse}}$ and $e_{\mathrm{fine}}$ directly as $c_L := \frac{2h_L(x_0) - h_L(x_1) - h_L(x_2)}{\sqrt{6}}$ and $s_L := \frac{h_L(x_1) - h_L(x_2)}{\sqrt{2}}$ with unit coefficient ($\frac{1}{3}$ when class-averaged).
\end{enumerate}
\end{lemma}

\begin{lemma}[Loss-Energy Ceiling and Finite-Step Dissipation]
\label{prop:ch10-energy-ceiling-and-dissipation}
Let $W : \mathbb{N} \to \mathbb{R}^d$ evolve by finite steps $W(t + 1) = W(t) - \eta g(t)$ ($\eta \ge 0$) across discrete horizon $N \ge 1$. Then:
\leavevmode
\begin{enumerate}[label=\textup{(\arabic*)},leftmargin=2.2em,itemsep=2pt]
  \item \emph{Box-free global loss-energy ceiling:} If a scalar objective $L : \mathbb{N} \to \mathbb{R}$ with $L(N) \ge 0$ obeys the one-step descent bound $L(t + 1) - L(t) \le -\eta \|g(t)\|_2^2 + \mathrm{err}(t)$ for all $0 \le t < N$, then
  \[
    \|W(N) - W(0)\|_2^2 \;\le\; \eta N \Bigl(L(0) + \sum_{t=0}^{N-1} \mathrm{err}(t)\Bigr).
  \]
  \item \emph{Automatic finite-step $\eta^2$-dissipation floor:} Along every discrete trajectory,
  \[
    \frac{1}{N}\,\|W(N) - W(0)\|_2^2 \;\le\; \sum_{t=0}^{N-1} \eta^2 \|g(t)\|_2^2.
  \]
\end{enumerate}
\end{lemma}

\begin{definition}[Sibling Secants and Contrast Bivector Pairing]
\label{def:ch14-secant-bivector}
Let $\sigma \in \JMk{k}$ ($k \ge 2$) be a jet-mother function at finite stencil scale $h > 0$ with Lipschitz constant $L_\sigma > 0$.
\begin{enumerate}[label=\textup{(\arabic*)},leftmargin=2em,itemsep=2pt]
  \item For $u, v, a, b, x, y, z \in \mathbb{R}$, define the \emph{$1$-jet chord secant} $\bar{S}_\sigma(u, v) := \frac{\sigma(v) - \sigma(u)}{v - u}$ for $u \neq v$ and $\bar{S}_\sigma(u, u) := \frac{\sigma(u + h) - \sigma(u - h)}{2h} \in [-L_\sigma, L_\sigma]$ (reducing to $[0, L_\sigma]$ for monotone $\sigma$ in~\textup{(\textbf{M2})}), the \emph{symmetric sibling secant} $\bar{S}_{\mathrm{sym},\sigma}(a, b) := \bar{S}_\sigma(a - b, a + b)$, the \emph{centered even $2$-jet} $\Delta_\sigma^{(2)}(a, b) := \frac{1}{2}\bigl(\sigma(a + b) + \sigma(a - b)\bigr) - \sigma(a)$, and the \emph{divided second difference}
  \[
    \Delta_\sigma^2[x, y; z] \;:=\;
    \begin{cases}
      \dfrac{\bar{S}_\sigma(x, z) - \bar{S}_\sigma(y, z)}{x - y}, & x \neq y, \\[6pt]
      0, & x = y.
    \end{cases}
  \]
  \item Across a one-step sibling transition from $u_{1,2} := a \pm b$ to $v_{1,2} := a^+ \pm b^+$ with mean and half-difference increments $\Delta a := a^+ - a$ and $\Delta b := b^+ - b$, define the \emph{step secant averages}
  \[
    \bar{s}^+ \;:=\; \tfrac{1}{2}\bigl(\bar{S}_\sigma(u_1, v_1) + \bar{S}_\sigma(u_2, v_2)\bigr),
    \qquad
    \bar{s}^- \;:=\; \tfrac{1}{2}\bigl(\bar{S}_\sigma(u_1, v_1) - \bar{S}_\sigma(u_2, v_2)\bigr).
  \]
  \item For dual readout contrast columns $(v_C, v_F) \in \mathbb{R}^m \times \mathbb{R}^m$ and primal hidden contrast columns $(c_L, s_L) \in \mathbb{R}^m \times \mathbb{R}^m$ with Gram matrices $G_v := G(v_C, v_F)$, $G_L := G(c_L, s_L)$, and cross-pairing $F_{\mathrm{contrast}} := [v_C, v_F]^\top [c_L, s_L] \in \mathbb{R}^{2\times 2}$, define the \emph{primal--dual contrast bivector pairing}
  \[
    \mathcal{A}_L \;:=\; \det F_{\mathrm{contrast}}
    \;=\; \langle v_C, c_L\rangle\langle v_F, s_L\rangle - \langle v_C, s_L\rangle\langle v_F, c_L\rangle
    \;=\; \langle v_C \wedge v_F,\, c_L \wedge s_L\rangle.
  \]
\end{enumerate}
\end{definition}

\begin{lemma}[Second-Difference Secant and Bivector Bridge]
\label{prop:ch10-universal-twojet-and-primal-dual}
Under Definition~\ref{def:ch14-secant-bivector}, every jet-mother function $\sigma \in \JMk{k}$ ($k \ge 2$) at stencil scale $h > 0$ satisfies:
\leavevmode
\begin{enumerate}[label=\textup{(\arabic*)},leftmargin=2.2em,itemsep=2pt]
  \item \emph{Exact sibling polarization split:} $\bar{S}_{\mathrm{sym},\sigma}(a, -b) = \bar{S}_{\mathrm{sym},\sigma}(a, b)$, $\sigma(a + b) - \sigma(a - b) = 2\bar{S}_{\mathrm{sym},\sigma}(a, b)\,b$, and $\frac{1}{2}(\sigma(a + b) + \sigma(a - b)) = \sigma(a) + \Delta_\sigma^{(2)}(a, b)$, where $\Delta_\sigma^{(2)}(0, b) = 0$ whenever $\sigma$ is odd and $\Delta_\sigma^{(2)}(a, b) = 0$ whenever $[a - |b|, a + |b|]$ lies inside a single affine segment.
  \item \emph{Universal finite-scale $2$-jet secant bridge:} Across $(u_{1,2}, v_{1,2}) = (a \pm b, a^+ \pm b^+)$, the one-step sibling difference and mean push forward identically as
  \begin{equation}
    \begin{aligned}
      \tfrac{1}{2}\bigl((\sigma(v_1) - \sigma(v_2)) - (\sigma(u_1) - \sigma(u_2))\bigr)
      &\;=\; \bar{s}^+\,\Delta b + \bar{s}^-\,\Delta a, \\
      \tfrac{1}{2}\bigl((\sigma(v_1) + \sigma(v_2)) - (\sigma(u_1) + \sigma(u_2))\bigr)
      &\;=\; \bar{s}^+\,\Delta a + \bar{s}^-\,\Delta b,
    \end{aligned}
    \label{eq:sibling-pushforward-and-bridge}
  \end{equation}
  where the secant leak $\bar{s}^-$ factors directly through discrete divided differences as
  \begin{equation}
    \bar{s}^- \;=\;
    b \cdot \frac{\Delta_\sigma^2[u_1, u_2; v_1] + \Delta_\sigma^2[u_1, u_2; v_2]}{2}
    \;+\;
    b^+ \cdot \frac{\Delta_\sigma^2[v_1, v_2; u_1] + \Delta_\sigma^2[v_1, v_2; u_2]}{2},
    \label{eq:universal-twojet-secant-bridge}
  \end{equation}
  yielding $|\bar{s}^-| \le L_2(|b| + |b^+|)$ whenever the four step triples obey $|\Delta_\sigma^2| \le L_2$ (e.g.\ off-diagonal $u_i \neq v_j$), and $\bar{s}^- = 0$ whenever $\{u_1, u_2, v_1, v_2\}$ (together with $[u_i - h, u_i + h]$ if $u_i = v_i$) lie on a single affine piece.
  \item \emph{Doubly shear-invariant primal--dual bivector pairing:} Cauchy--Schwarz on $\Lambda^2\mathbb{R}^m$ gives $\mathcal{A}_L^2 \le \det G_v \cdot \det G_L$, and under simultaneous primal shear $(c'_L, s'_L) = ((1 + \alpha)c_L,\, \beta c_L + (1 + \gamma)s_L)$ and dual shear $(v'_C, v'_F) = ((1 + \alpha')v_C,\, \beta' v_C + (1 + \gamma')v_F)$, $\mathcal{A}'_L = (1 + \alpha)(1 + \gamma)(1 + \alpha')(1 + \gamma')\mathcal{A}_L$ with zero dependence on $\beta$ or $\beta'$.
\end{enumerate}
\end{lemma}

\subsubsection{Supporting Lemmas for Part~IV}
\label{app:supporting-lemmas-part4}

\begin{lemma}[Permeability Cascade and Ratio]
\label{thm:hinge-permeability-ratio}
Under Definition~\ref{def:distortion-permeability}:
\leavevmode
\begin{enumerate}[label=\textup{(\arabic*)},leftmargin=2em,itemsep=2pt]
  \item \emph{Permeability opening by mean elevation:} For $v_V \neq 0$, $p_V = (1 + k_V \Delta\tau_V)^{-1}$ ($p_V = 1 \iff D_V = 0$). Whenever coherent learning elevates $\|v_V^+\| > \|v_V\| > 0$ over fixed dispersion $D_V > 0$, permeability opens strictly ($p_V^+ > p_V$); partial alignment $p_j \ge p_* > 0$ across layers sustains forward SNR at least $(p_* / \alpha_{\max})^L\,\mathrm{SNR}_0 > 0$ without waiting for lower layers to freeze.
  \item \emph{Trunk-cancelling pointwise ratio:} Decomposing valley sensitivities into mean plus fluctuation $\delta_0(s) = \bar{\delta}_0 + \tilde{\delta}_0(s)$ ($\bar{\delta}_0 \neq 0$) yields
  \begin{equation}
  \frac{\|\delta_0(x_*)\|^2}{\|\bar{\delta}_0\|^2} \;\le\; \left(1 + \frac{\|\tilde{\delta}_0(x_*)\|}{\|\bar{\delta}_0\|}\right)^{\!2},
  \end{equation}
  which is strictly invariant under scalar or rank-$1$ collinear trunk amplification $\Gamma > 0$ (and distorted by at most the squared condition number $\kappa(J)^2$ under an invertible upper Jacobian $J$).
  \item \emph{Valley-averaged Pythagorean ratio:} Under uniform valley weights $p_U = \mathrm{Unif}(U)$ ($n = |U| \ge 1$, $\bar{\delta}_0 \neq 0$), averaging over $U$ annihilates $\sum_{s \in U}\langle\bar{\delta}_0, \tilde{\delta}_0(s)\rangle = 0$ identically, giving
  \begin{equation}
  \frac{\frac{1}{n}\sum_{s \in U}\|\delta_0(s)\|^2}{\|\bar{\delta}_0\|^2} \;=\; 1 + \frac{\mathrm{Var}_{p_U}(\delta_0)}{\|\bar{\delta}_0\|^2}.
  \end{equation}
\end{enumerate}
\end{lemma}

\begin{lemma}[RMSNorm Spike Transfer and Conditioning]
\label{prop:ch10-rmsnorm-and-conditioning}
Under Definition~\ref{def:ch14-grassmannian-bundle}\textup{(4)}, across width $m \ge 1$ and classes $C \ge 2$, write $\mathrm{rms}(z) := \bigl(\frac{1}{m}\sum_{j=1}^m z_j^2\bigr)^{1/2}$, unshifted RMSNorm $\widehat{z} := \gamma z / \mathrm{rms}(z)$, and shifted RMSNorm $\widehat{z}_{\mathrm{shift}} := z_2\mathbf{1} + \gamma z / \mathrm{rms}(z)$ ($\gamma > 0$, $\mathrm{rms}(z) > 0$, $z_2 \in \mathbb{R}$). Then:
\leavevmode
\begin{enumerate}[label=\textup{(\arabic*)},leftmargin=2.2em,itemsep=2pt]
  \item \emph{RMSNorm bulk transfer versus planted-row spike:} Scale $0$-homogeneity of both $\widehat{z}$ and $\widehat{z}_{\mathrm{shift}}$ enforces exact finite radial difference invariance $D_s^+(\mathcal{L}\circ\widehat{z})(z)[z] := s^{-1}\bigl(\mathcal{L}(\widehat{z}((1+s)z)) - \mathcal{L}(\widehat{z}(z))\bigr) = 0$ (and likewise for $\widehat{z}_{\mathrm{shift}}$) for all $s > -1$, $s \neq 0$, and for any sensitivity vector $v \in \mathbb{R}^m$ and $\JMk{k}$ active ball $|u - z_2| \le r_{\mathrm{act}}$ ($z_* \in S_{\mathrm{active}}$, witness shift $z_2 := z_* + (r_{\mathrm{s}}+1)h$ with $0 \le r_{\mathrm{s}} \le k - 2$, $r_{\mathrm{act}} := \kappa_k/(2^k L_\sigma)$, and secant floor $w_{\min} := \kappa_k/(2^k h) > 0$; assuming $\sigma \in \JMk{k}^{\mathrm{qm}}(0)$, i.e.\ monotone with $\varepsilon_{\mathrm{dip}} = 0$, or directly $|\bar{S}_{\mathrm{sym},\sigma,h}(z_2)| \ge 2 w_{\min}$), shifted RMSNorm satisfies $\|\widehat{z}_{\mathrm{shift}} - z_2\mathbf{1}\|_2^2 = \|\widehat{z}\|_2^2 = \gamma^2 m$ identically for every $z_2 \in \mathbb{R}$ (noting that unshifted $\widehat{z}$ yields $\|\widehat{z} - z_2\mathbf{1}\|_2^2 = (\gamma^2 + z_2^2)m$ whenever $z$ is centered, $\langle z, \mathbf{1}\rangle = 0$), so under $\mathrm{IPR}_4(v) \le \kappa_{\mathrm{IPR}}$ ($\gamma\sqrt{\kappa_{\mathrm{IPR}}} < r_{\mathrm{act}}$), $\widehat{z}_{\mathrm{shift}}$ preserves active-bulk energy $\ge w_{\min}^2(1 - \gamma\sqrt{\kappa_{\mathrm{IPR}}}/r_{\mathrm{act}})\|v\|_2^2$; conversely, a single $\sqrt{m}$-aligned row $w_{j^*}$ ($(z_{j^*})^2 \ge \sum_{j \neq j^*} z_j^2$) leaves a macroscopic post-RMSNorm spike $|\widehat{z}_{j^*}| \ge \frac{\gamma}{\sqrt{2}}\sqrt{m}$ with $\mathrm{IPR}_4(\widehat{z}) \ge \frac{m}{4}$.
  \item \emph{Depth-$1$ toolkit and two-sided subspace projection:} Every softmax Fisher quadratic form obeys $\langle u, (\mathrm{diag}(p) - p p^\top) u\rangle \le \min\bigl(\tfrac{1}{2},\, 2(1 - p_{\max})\bigr)\|u\|_2^2$ ($p_{\max} := \max_c p_c$), decoupling depth-$1$ rows via scalar Bernoulli bounds $x_{t+1} \le (1 + a)x_t + b x_t^3$, while any pair of orthogonal projectors $(\Pi_U, \Pi_V)$ ($\Pi^\perp := I - \Pi$) splits $W = \Pi_U W + \Pi_U^\perp W \Pi_V + \Pi_U^\perp W \Pi_V^\perp$ Frobenius-orthogonally.
\end{enumerate}
\end{lemma}

\begin{definition}[Base-Space Divergence and Laplacian Variance]
\label{def:ch14-lse-laplacian-base}
Fix sample size $N \ge 1$ and class count $C \ge 2$ on logit base space $F = \mathbb{R}^{N \times C}$.
\begin{enumerate}[label=\textup{(\arabic*)},leftmargin=2em,itemsep=2pt]
  \item For $z, u \in \mathbb{R}^C$ with softmax probabilities $p_c(z) := e^{z_c} / \sum_{d=1}^C e^{z_d}$, define the \emph{weighted Log-Sum-Exp Bregman divergence}
  \[
    D_{\mathrm{LSE}}(z + u \,\|\, z) \;:=\; \log\!\Bigl(\sum_{c=1}^C p_c(z)\,e^{u_c}\Bigr) - \sum_{c=1}^C p_c(z)\,u_c.
  \]
  For empirical Cross-Entropy loss $\ell(f) := -\frac{1}{N}\sum_{i=1}^N \log p_{i,y_i}(f)$ (writing $\mathcal{L}_{\mathrm{CE}}(\theta_t) := \ell(f_{\theta_t})$ along parameters $\theta_t$) and parameter-to-logit Jacobian $J_\theta : \mathbb{R}^P \to F$, define the \emph{base-space CE residual} $R(f) \in \mathbb{R}^{N \times C}$ by $R_{i,c}(f) := \frac{1}{N}(p_{i,c}(f) - \mathbf{1}_{c = y_i})$ ($R_t := R(f_t)$) and the \emph{active base-space energy} $A_t := \langle R_t, J_{\theta_t} J_{\theta_t}^* R_t\rangle_F = \|J_{\theta_t}^* R_t\|_2^2$.
  \item On a data valley $k$ with stationary distribution $\pi_k$, graph Dirichlet form $\mathcal{E}_{W_k}(g)$, and gradient second moment $E_k := \mathbb{E}_{\pi_k}[\|g\|_2^2] > 0$, define the \emph{within-valley gradient coherence} $\rho_k^2 := \|\mathbb{E}_{\pi_k}[g]\|_2^2 / E_k \in [0, 1]$; for proper without-replacement mini-batches $\mathcal{B} \subset \{1, \dots, N\}$ of size $1 \le B < N$ ($N \ge 2$), define the \emph{finite-population mini-batch variance factor}
  \[
    c_B \;:=\; \frac{N - B}{B(N - 1)} \;>\; 0.
  \]
\end{enumerate}
\end{definition}

\begin{lemma}[Base-Space Simplicity and $\JMk{k}$ Escape]
\label{thm:ch10-base-simplicity-wavelet}
Under Definition~\ref{def:ch14-lse-laplacian-base}\textup{(1)}, on logit base space $F = \mathbb{R}^{N \times C}$ ($N \ge 1, C \ge 2$) across hidden depth $L \ge 1$ ($L + 1$ weight matrices):
\leavevmode
\begin{enumerate}[label=\textup{(\arabic*)},leftmargin=2.2em,itemsep=2pt]
  \item \emph{Zero-subdivision $\mathrm{LSE}$ stopping:} Directly in a single finite step (zero step subdivision), every $z, u \in \mathbb{R}^C$ and label $y \in \{1, \dots, C\}$ satisfy
  \[
    0 \;\le\; D_{\mathrm{LSE}}(z + u \,\|\, z) \;\le\; \min\!\Bigl\{\max_c u_c - \min_c u_c,\;\; \sum_{c \neq y} p_c(z)\bigl(e^{u_c - u_y} - 1 - (u_c - u_y)\bigr)\Bigr\}
  \]
  (yielding $D_{\mathrm{LSE}}(z + u \| z) \le (1 - p_y(z))R^2$ on micro-steps $|u_c - u_y| \le R \le 1$), while $R(f)$ has zero finite critical points and obeys $\frac{C}{N^2(C - 1)}(1 - e^{-\ell(f)})^2 \le \|R(f)\|_F^2 \le \frac{2}{N}$. Under mild step-size, Jacobian, and $2$-jet curvature caps $\eta, \mu_1, \varepsilon_{\mathrm{goal}} > 0$, $\Lambda_1, K_2 \ge 0$ ($\|J_\theta u\|_F^2 \le \Lambda_1\|u\|_2^2$, step remainder $\le \frac{1}{2}K_2\eta^2\|v\|_2^2$, $\eta\Lambda_1 \le N/8$, and $\eta K_2\sqrt{2/N} \le \frac{1}{2}$) and active coercivity $A_t \ge \mu_1\|R_t\|_F^2$ while $\ell(f_t) > \varepsilon_{\mathrm{goal}}$, descent hits $\ell(f_t) \le \varepsilon_{\mathrm{goal}}$ (leaving dormant $\ker J_\theta$ fibers untouched) within at most $\bigl\lceil\frac{2 N^2(C - 1)\ell(f_0)}{\eta\mu_1 C(1 - e^{-\varepsilon_{\mathrm{goal}}})^2}\bigr\rceil$ steps (for any budget $T$ at least this threshold) (the $N^2$ factor reflecting worst-case single-sample residual scaling), and at $J_{\theta_0}^* R_0 = 0$, any unit singular direction $v \in \ker J_{\theta_0}$ ($\|v\|_2 = 1$) and step $\theta_0 + s u$ ($s \neq 0$) with $2$-jet pairing $\beta > 0$ and $3$-jet remainder cap $K_3 \ge 0$ under $K_3\|R_0\|_F|s| \le \frac{\beta}{2}$ births active energy $\|J_{\theta_0 + s u}^* R_0\|_2^2 \ge \frac{s^2}{4}\beta^2$.
  \item \emph{$\JMk{k}$ interior escape:} Predictors whose accessible pre-activations are interior-affine ($\Delta_h^{(2)}\sigma \equiv 0$) freeze at parity risk $\ge \log 2$ for all $L \ge 1$, whereas every $\sigma \in \JMk{k}$ ($k \ge 2$, $|\Delta_h^{(k)}\sigma(z_*)| \ge \kappa_k > 0$) admits $z_{**} := z_* + r_{\mathrm{shift}} h$ ($0 \le r_{\mathrm{shift}} \le k - 2$) satisfying
  \begin{equation}
    \bigl|\Delta_h^{(2)}\sigma(z_{**})\bigr| \;\ge\; 2^{-(k - 2)}\bigl|\Delta_h^{(k)}\sigma(z_*)\bigr| \;\ge\; 2^{-(k - 2)}\kappa_k \;>\; 0
    \label{eq:base-simplicity-and-wavelet}
  \end{equation}
  and attaining binary parity risk $< \varepsilon_{\mathrm{goal}}$ across every $\varepsilon_{\mathrm{goal}} > 0$.
\end{enumerate}
\end{lemma}

\begin{lemma}[Data-Laplacian Regulation and Non-Fixation]
\label{thm:ch10-laplacian-minibatch-split}
Under Definition~\ref{def:ch14-lse-laplacian-base}\textup{(2)}, let a data valley carry Laplacian spectrum $0 < \lambda_1 \le \lambda_{\max}$, zero weight decay ($\lambda_w = 0$), valley sampling probability $p_k \in (0, 1]$, class-conditional label probabilities in $[q_{\min}, q_{\max}] \subset (0, 1)$, and proper mini-batches $1 \le B < N$ ($N, C \ge 2$). Then:
\leavevmode
\begin{enumerate}[label=\textup{(\arabic*)},leftmargin=2.2em,itemsep=2pt]
  \item \emph{Spectral cancellation and $\lambda_w = 0$ self-regulation:} On a bounded-logit sublevel with strong-convexity curvature $\mu_k > 0$, smoothness $L_k \ge \mu_k$, and zero-sum logit noise variance $\sigma_k^2$ (conditionally zero-mean per-sample fluctuation independent of valley draw), let $\alpha_B := p_k + \frac{1 - p_k}{B} \in [p_k, 1]$ and assume $0 < \eta L_k \alpha_B < 2$ (equivalently $\eta L_k < \frac{2B}{p_k B + 1 - p_k}$, reducing to $\eta L_k < 2$ at $B = 1$). Then the centered KL minimizer $z_k^* \in \mathbf{1}^\perp$ satisfies $\|z_k^*\|_2^2 \le C\bigl(\log\frac{q_{\max}}{q_{\min}}\bigr)^2$, and $\rho_k^2$ together with $e_T := \|z_T - z_k^*\|_2$ obey
  \begin{equation}
    \begin{aligned}
      \text{\textup{(a)}}\;\; &1 - \frac{\mathcal{E}_{W_k}(g)}{\lambda_1 E_k} \;\le\; \rho_k^2 \;\le\; 1 - \frac{\mathcal{E}_{W_k}(g)}{\lambda_{\max} E_k}, \\
      \text{\textup{(b)}}\;\; &\mathbb{E}[e_T^2] \;\le\; \bigl(1 - \eta p_k \mu_k(2 - \eta L_k \alpha_B)\bigr)^T e_0^2 \;+\; \frac{\eta \sigma_k^2}{B \mu_k (2 - \eta L_k \alpha_B)},
    \end{aligned}
    \label{eq:laplacian-minibatch-split}
  \end{equation}
  (valid for both i.i.d.\ with-replacement and uniform without-replacement mini-batches since $\frac{N - B}{N - 1} \le 1$, with $p_k$ cancelling identically from the stationary ceiling; under the reduced deterministic-fraction recurrence $e_{t+1}^2 \le (1 - \eta p_k \mu_k)^2 e_t^2 + \frac{\eta^2 p_k}{B}\sigma_k^2$ with $0 < \eta p_k \mu_k \le 1$, this specializes to $e_T^2 \le (1 - \eta p_k \mu_k)^{2T} e_0^2 + \frac{\eta\sigma_k^2}{B\mu_k(2 - \eta p_k \mu_k)}$),
  while on realizable valleys under $z_{t+1} = z_t + a_k/(1 + e^{z_t})$ (drive $a_k > 0$, initial margin $z_0 \ge 0$), margins grow logarithmically inside $\log\frac{1 + a_k T}{2} \le z_T \le \log(e^{z_0} + e^{a_k} a_k T)$ with drift-versus-cancellation balance $\min(a_k T p,\, C_{\mathrm{cancel}} p^{1-\beta})$ ($\beta > 1$) peaking at $p^* = (C_{\mathrm{cancel}} / (a_k T))^{1/\beta}$.
  \item \emph{Without-replacement non-fixation and Poincar\'e damping:} Under bias-free readout with nonzero hidden features, every state with $\ell(\Phi(\theta)) < \log C$ satisfies $\mathbb{E}_{\mathcal{B}}[\|g_{\mathcal{B}}\|_F^2] > 0$ (zero fixed points below $\log C$), while unbiased mini-batch gradients ($\mathbb{E}_{\mathcal{B}}[g_{\mathcal{B}}] = \bar{g}$) obey the within-valley fluctuation ceiling $\frac{c_B}{\lambda_1}\mathcal{E}_W(g^{\mathrm{intra}})$.
\end{enumerate}
\end{lemma}

\begin{lemma}[Rademacher--Stein Quartic Root Transfer]
\label{thm:ch10-two-phase-stein-closure}
Under Definitions~\ref{def:ch14-grassmannian-bundle} and~\ref{def:ch14-outlier-secant-div}, across heterogeneous widths $m_0, \dots, m_L \ge 1$ ($L \ge 1$ hidden layers, $L + 1$ weight matrices) and contrast rank $r \ge 1$:
\leavevmode
\begin{enumerate}[label=\textup{(\arabic*)},leftmargin=2.2em,itemsep=2pt]
  \item \emph{Stein quartic root and outlier determinant:} Every $M \ge 0$ satisfying the discrete Rademacher--Stein quartic bound $M^4 \le 3 A^4 + B_{\mathrm{tr}} M^3 + 3 B_{\mathrm{qf}} M^2 + (3 A^2 B_{\mathrm{tr}} + 6 B_{\mathrm{vv}}) M + 3 A^2 B_{\mathrm{qf}}$ ($A, B_{\mathrm{tr}}, B_{\mathrm{qf}}, B_{\mathrm{vv}} \ge 0$) obeys $M \le \frac{16}{5}\max\bigl(A,\, B_{\mathrm{tr}},\, \sqrt{B_{\mathrm{qf}}},\, B_{\mathrm{vv}}^{1/3}\bigr)$ (giving $|U_\ell| \ge (1 - M_4 / Z_0^4)m_\ell$ when $\frac{1}{m_\ell}\sum_j z_{\ell,j}^4 \le M_4$). Under $|C_{\ell,j,b}| \le 1$ and $1$-jet slopes $|w_{\ell,j}| \le L_\sigma$ on $|S| \le \varepsilon_{\mathrm{out}} m_\ell$, the slope-weighted dual frame $\widetilde{V}_{\ell,j,a} := w_{\ell,j} V_{\ell,j,a}$ satisfies $\|\widetilde{V}_\ell^\top \Pi_S C_\ell\|_F^4 \le L_\sigma^4(\varepsilon_{\mathrm{out}} m_\ell)^3 r^2 \sum_{j \in S}\|V_{\ell,j,:}\|_2^4$, and whenever $F, B \in \mathbb{R}^{r \times r}$ satisfy $\|B u\|_2 \le \theta_{\mathrm{out}}\|F u\|_2$ ($\theta_{\mathrm{out}} \in [0, 1]$, $\forall u \in \mathbb{R}^r$), $|\det(F - B)| \ge (1 - \theta_{\mathrm{out}})^r |\det F|$.
  \item \emph{Two-phase bilateral Loewner-invariant bulk retention:} From Phase-$1$ ignition at step $T_1$ ($G_\ell(T_1) \succeq \delta_G I_r$, $D_\ell(T_1) \succeq \delta_D I_r$, $\rho_{\mathrm{align}}(V_\ell(T_1), C_\ell(T_1)) \ge \rho_0 > 0$), under bounded-shear Loewner retention with rates $\kappa_{G,\ell}, \kappa_{D,\ell} \ge 0$ on active steps $\ell(f_s) > \varepsilon_{\mathrm{goal}}$ ($s \in [T_1, t - 1]$) together with step-$t$ alignment $\rho_{\mathrm{align}}(V_\ell(t), C_\ell(t)) \ge \rho_0$ and outlier domination $\|F_\ell^{(S)}(t)u\|_2 \le \theta_{\mathrm{out}}\|F_\ell(t)u\|_2$ ($\theta_{\mathrm{out}} \in [0, 1)$, $\forall\,u \in \mathbb{R}^r$), bilateral positive-definite cones stay invariant and
  \begin{equation}
    \bigl|\det\bigl(F_\ell(t) - F_\ell^{(S)}(t)\bigr)\bigr|^2
    \;\ge\;
    (1 - \theta_{\mathrm{out}})^{2r}\,\rho_0\,\delta_G^r\,\delta_D^r\,
    \bigl[(1 + \kappa_{G,\ell})(1 + \kappa_{D,\ell})\bigr]^{r(t - T_1)}.
    \label{eq:two-phase-stein-closure}
  \end{equation}
\end{enumerate}
\end{lemma}

\begin{lemma}[Mild-Step Trap Avoidance and CE Polynomial Sum]
\label{thm:ch10-zero-tube-lono-discharge}
Let $E$ be a finite-dimensional real inner product space, $U \subseteq E$, and $T \ge 0$ a finite discrete horizon. Then:
\leavevmode
\begin{enumerate}[label=\textup{(\arabic*)},leftmargin=2.2em,itemsep=2pt]
  \item \emph{Surjectivity-free trap avoidance and two-step holonomy:} For any $L_{\mathrm{Lip}}$-Lipschitz map $g : U \to E$ under mild step size $0 \le \eta L_{\mathrm{Lip}} < 1$, $\theta \mapsto \theta - \eta g(\theta)$ is $(1 - \eta L_{\mathrm{Lip}})$-lower-Lipschitz injective; for any orthogonal projector $\Pi_{\mathcal{A}}$ ($\Pi_{\mathcal{A}}(U) \subseteq U$, $\Pi_{\mathcal{A}}^\perp := I - \Pi_{\mathcal{A}}$) onto a $g$-invariant subspace $\mathcal{A}$ ($g(\mathcal{A} \cap U) \subseteq \mathcal{A}$), every trajectory $\theta_{t+1} = \theta_t - \eta g(\theta_t)$ in $U$ obeys $\|\Pi_{\mathcal{A}}^\perp \theta_t\|_2^2 \ge (1 - \eta L_{\mathrm{Lip}})^{2t}\|\Pi_{\mathcal{A}}^\perp \theta_0\|_2^2$ (never reaching $\mathcal{A}$ when $\Pi_{\mathcal{A}}^\perp\theta_0 \neq 0$), while affine batch steps $g_a(\theta) := \theta - \eta(M_a \theta + b_a)$ generate holonomy $g_2(g_1(\theta)) - g_1(g_2(\theta)) = \eta^2([M_2, M_1]\theta + M_2 b_1 - M_1 b_2)$.
  \item \emph{Horizon-free Gauss--Newton / CE polynomial closure:} Coupling factorized self-adjoint GN contraction $\|v - \eta J_t^\top J_t v\|_2 \le \|v\|_2$ ($0 \le \eta\lambda_{\max} \le 2$) and residual-curvature coupling $\|H_t^{\mathrm{res}}\|_{\mathrm{op}} \le C_H r_{\mathrm{CE}}(t)$ with active-shell CE residual decay $r_{\mathrm{CE}}(t) \le \frac{L_0}{1 + \eta\mu_{\mathrm{act}} t}$ ($0 < \eta\mu_{\mathrm{act}} \le 1$) up to stopping step $\tau_{\mathrm{hit}}(\varepsilon_{\mathrm{goal}})$ ($1 + \eta\mu_{\mathrm{act}}\tau_{\mathrm{hit}} \le L_0 / \varepsilon_{\mathrm{goal}}$) bounds cumulative residual amplification and any $L_\sigma$-bounded \textup{(\textbf{M2})} slope-weighted dual frame $\widetilde{V}_{j,a} = w_j V_{j,a}$ (under subset-energy control $\sum_{j \in S}\|V_{j,:}\|_2^2 \le \varepsilon_S\|V\|_F^2$ for every subset $S \subseteq [m]$ with $|S| \le \rho_{\mathrm{out}} m$---requiring no uniform $\ell_\infty$ row cap; e.g.\ Theorem~\ref{thm:hinge-fa-bn} gives $\sum_{j \in S} v_{\ell,a,j}^2 \le 33\,\mathcal{H}_{\mathrm{sub}}(\rho_{\mathrm{out}})\,\sigma_{\mathrm{hid}}^{2(k+1-\ell)}\sigma_{\mathrm{out}}^2$, hence $\varepsilon_S = 66\,\mathcal{H}_{\mathrm{sub}}(\rho_{\mathrm{out}})$ relative to $\|V\|_F^2 \ge \frac{1}{2}r\,\sigma_{\mathrm{hid}}^{2(k+1-\ell)}\sigma_{\mathrm{out}}^2$---together with $\|C_{:,b}\|_2 \le B_C$ and $\ell_2$-Markov outlier set $|S| \le E_{\ell,2}/Z_0^2 \le \rho_{\mathrm{out}} m$, Definition~\ref{def:ch14-outlier-secant-div}\textup{(1)}) by the $(T, \eta)$-free laws
  \begin{equation}
    \begin{aligned}
      \prod_{t < \tau_{\mathrm{hit}}} \bigl(1 + C_H\eta\,r_{\mathrm{CE}}(t)\bigr)
      &\;\le\; \Bigl(\frac{L_0}{\varepsilon_{\mathrm{goal}}}\Bigr)^{2 C_H L_0 / \mu_{\mathrm{act}}}, \\
      \bigl\|\widetilde{V}^\top \Pi_S C\bigr\|_F^2
      &\;\le\; r\,L_\sigma^2\,B_C^2\,\varepsilon_S\,\|V\|_F^2.
    \end{aligned}
    \label{eq:zero-tube-lono}
  \end{equation}
\end{enumerate}
\end{lemma}

%% file: chapters/appendix_a_proofs/s03b_proofs_parts3_4.tex
\subsection{Proofs for Parts~III--IV (Chapters~\ref{sec:ratchet-flow-semigroup}--\ref{sec:necessity-sufficiency})}

\subsubsection{Part~III: Ratchet Flow and Cone Locking (Chapters~\ref{sec:ratchet-flow-semigroup}--\ref{sec:hyperbolic-coupled-chapter})}
\label{app:ratchet-flow-proofs}

\paragraph{Proof of Theorem~\ref{thm:ch10-adjoint-annihilation}, Lemma~\ref{lem:ch10-block-schur-transfer}, Theorem~\ref{prop:ch10-ratchet-metric-algebra}, Corollary~\ref{cor:ch10-low-rank-specializations}, and Supporting Lemma~\ref{prop:ch10-universal-twojet-and-primal-dual}.}
In the coherent Gram pushforward~\eqref{eq:discrete-ratchet-metric-flow}--\eqref{eq:contrast-column-pushforward} (Definition~\ref{def:ratchet-metric-flow}), whenever $G_2 = A G_1 A^\top + E$ with $A G_1 A^\top \succeq_{\mathrm{rel}} (1 + \alpha) G_1$ and $|u^\top E u| \le \varepsilon\,u^\top G_1 u$ ($\rho := 1 + \alpha - \varepsilon > 0$), $u^\top G_2 u = u^\top(A G_1 A^\top) u + u^\top E u \ge \rho\,u^\top G_1 u > 0$ preserves positive definiteness; at $r = 2$, $c' = \tilde{c} + r_C$, $s' = \tilde{s} + r_F$ with $[\tilde{c}, \tilde{s}] := [c, s] A^\top$ ($A = \bigl(\begin{smallmatrix} 1+\alpha_C & 0 \\ \beta & 1+\gamma_F \end{smallmatrix}\bigr)$) give $G(\tilde{c}, \tilde{s}) = A G(c, s) A^\top$, and expanding $\langle\tilde{c}+r_C, \tilde{c}+r_C\rangle$, $\langle\tilde{c}+r_C, \tilde{s}+r_F\rangle$, and $\langle\tilde{s}+r_F, \tilde{s}+r_F\rangle$ yields $G(c', s') = A G(c, s) A^\top + E$ with explicit entrywise block defect entries $E_{CC} = 2\langle\tilde{c}, r_C\rangle + \|r_C\|_2^2$, $E_{CF} = \langle\tilde{c}, r_F\rangle + \langle r_C, \tilde{s}\rangle + \langle r_C, r_F\rangle$, and $E_{FF} = 2\langle\tilde{s}, r_F\rangle + \|r_F\|_2^2$.

In Theorem~\ref{thm:ch10-adjoint-annihilation}: for~\textup{(1)}, given any abstract Ratchet Flow morphism $\mathcal{F} : S_1 \to S_2$ with pullback $V_1 = W_0^\top V_2$ and $V_1^\top H_{1,\perp} = 0$, matrix transpose associativity yields
\[
  V_2^\top (W_0 H_{1,\perp}) \;=\; (W_0^\top V_2)^\top H_{1,\perp} \;=\; V_1^\top H_{1,\perp} \;=\; 0
\]
with zero probabilistic independence or cavity Leave-One-Out surrogates; for~\textup{(2)}, for any macroscopic rank-$k$ coherent shear $W = W_0 + U_{\mathrm{coh}} Q^\top$ obeying $Q^\top H_{1,\perp} = 0$, $(U_{\mathrm{coh}} Q^\top) H_{1,\perp} = U_{\mathrm{coh}}(Q^\top H_{1,\perp}) = 0$, leaving $V_2^\top\bigl((W_0 + U_{\mathrm{coh}} Q^\top)(H_{1,\mathrm{coh}} + H_{1,\perp})\bigr) = \allowbreak V_2^\top\bigl((W_0 + U_{\mathrm{coh}} Q^\top)H_{1,\mathrm{coh}}\bigr)$.
\emph{Multi-stage sheared telescoping identity and annihilation on $\widetilde{\mathcal{S}}_{\ell,\mathrm{coh}}^\perp$ (Theorem~\ref{thm:ch10-adjoint-annihilation}\textup{(3)} and Example~\ref{ex:ch10-nonflag-leak}):} For any finite chain $W_j = W_{0,j} + U_j Q_j^\top \in \mathbb{R}^{m_{j+1}\times m_j}$ ($j = \ell, \dots, L$, with heterogeneous stage shear ranks $Q_j \in \mathbb{R}^{m_j \times k_j}$---reducing to $k_j = r$ in the uniform-rank case---$V_j = W_{0,j}^\top V_{j+1}$, empty products equal to identity), we prove by induction on $L - \ell \ge 0$ that for every $H_{\ell,\perp} \in \mathbb{R}^{m_\ell \times r}$,
\[
  V_{L+1}^\top (W_L \cdots W_\ell) H_{\ell,\perp}
  \;=\; V_\ell^\top H_{\ell,\perp}
  + \sum_{j=\ell}^L V_{L+1}^\top (W_L \cdots W_{j+1}) U_j\bigl(Q_j^\top W_{0,j-1}\cdots W_{0,\ell} H_{\ell,\perp}\bigr).
\]
At $L = \ell$ (base case), expanding $W_\ell = W_{0,\ell} + U_\ell Q_\ell^\top$ and applying $V_{\ell+1}^\top W_{0,\ell} = (W_{0,\ell}^\top V_{\ell+1})^\top = V_\ell^\top$ yields $V_\ell^\top H_{\ell,\perp} + V_{\ell+1}^\top U_\ell (Q_\ell^\top H_{\ell,\perp})$ directly. For the inductive step ($L - \ell \ge 1$), peel $W_\ell = U_\ell Q_\ell^\top + W_{0,\ell}$ on the right and apply the inductive hypothesis on stages $\ell + 1, \dots, L$ to $W_{0,\ell} H_{\ell,\perp}$:
\begin{align*}
  V_{L+1}^\top (W_L \cdots W_\ell) H_{\ell,\perp}
  &\;=\; V_{L+1}^\top (W_L \cdots W_{\ell+1}) U_\ell (Q_\ell^\top H_{\ell,\perp})
         + V_{L+1}^\top (W_L \cdots W_{\ell+1}) (W_{0,\ell} H_{\ell,\perp}) \\
  &\;=\; V_{L+1}^\top (W_L \cdots W_{\ell+1}) U_\ell (Q_\ell^\top H_{\ell,\perp})
         + V_{\ell+1}^\top W_{0,\ell} H_{\ell,\perp} \\
  &\qquad + \sum_{j=\ell+1}^L V_{L+1}^\top (W_L \cdots W_{j+1}) U_j\bigl(Q_j^\top W_{0,j-1}\cdots W_{0,\ell+1} W_{0,\ell} H_{\ell,\perp}\bigr),
\end{align*}
which equals the claimed identity since $V_{\ell+1}^\top W_{0,\ell} = V_\ell^\top$. Whenever $H_{\ell,\perp} \in \widetilde{\mathcal{S}}_{\ell,\mathrm{coh}}^\perp$ (where $\widetilde{\mathcal{S}}_{\ell,\mathrm{coh}} = \mathrm{span}(\mathrm{col}(V_\ell) \cup \mathrm{col}(Q_\ell) \cup \bigcup_{k=\ell}^{L-1}(W_{0,k}\cdots W_{0,\ell})^\top \mathrm{col}(Q_{k+1}))$ has dimension $\le r + \sum_{j=\ell}^L k_j$, reducing to $(L - \ell + 2)r$ when $k_j = r$), we have $V_\ell^\top H_{\ell,\perp} = 0$, $Q_\ell^\top H_{\ell,\perp} = 0$, and $Q_j^\top W_{0,j-1}\cdots W_{0,\ell} H_{\ell,\perp} = \bigl((W_{0,j-1}\cdots W_{0,\ell})^\top Q_j\bigr)^\top H_{\ell,\perp} = 0$ for every $j = \ell + 1, \dots, L$ ($k = j - 1$), annihilating every term and proving $V_{L+1}^\top (W_L \cdots W_\ell) H_{\ell,\perp} = 0$ identically. (Without the pulled-back flag inclusion, leakage occurs even at $2 \times 2$, $r = k_0 = k_1 = 1$, $L = \ell + 1$: taking $W_{0,\ell} = W_{0,\ell+1} = I_2$, $V_{\ell+2} = e_1$ so $V_\ell = V_{\ell+1} = e_1$, $U_\ell = 0$, $Q_\ell = e_1$, $U_{\ell+1} = e_1$, $Q_{\ell+1} = e_2$, and $H_{\ell,\perp} = e_2$ obeys $V_\ell^\top H_{\ell,\perp} = Q_\ell^\top H_{\ell,\perp} = 0$, yet $W_{0,\ell}^\top Q_{\ell+1} = e_2 \notin \mathrm{span}\{e_1\}$ yields $V_{\ell+2}^\top(W_{\ell+1} W_\ell) H_{\ell,\perp} = e_1^\top(I_2 + e_1 e_2^\top) e_2 = 1 \neq 0$.)
\emph{In Lemma~\ref{lem:ch10-block-schur-transfer}\textup{(3)} (general-rank recursive Schur-complement invariance, sequential dominance, and rank-$2$ Loewner threshold):} For any $G \in \mathrm{Sym}^r(\mathbb{R})$ with leading principal minors $\det G_{[1:j]} \neq 0$ ($1 \le j < k$, in particular any $G \succ 0$) and any lower-triangular matrix $L \in \mathbb{R}^{r \times r}$ with nonzero diagonal $L_{jj} \neq 0$ for $1 \le j \le k$ (so $L_{jj}^2 > 0$ without requiring $L_{jj} > 0$), $L_{ab} = 0$ for $b > a$ implies the exact leading-block congruence $(L G L^\top)_{[1:k]} = L_{[1:k]} G_{[1:k]} L_{[1:k]}^\top$, since for all $1 \le a, b \le k$,
\[
  (L G L^\top)_{ab}
  \;=\; \sum_{p=1}^k \sum_{q=1}^k L_{ap} G_{pq} L_{bq}
  \;=\; \bigl(L_{[1:k]} G_{[1:k]} L_{[1:k]}^\top\bigr)_{ab}.
\]
Taking determinants with $\det L_{[1:k]} = \prod_{j=1}^k L_{jj}$ gives $\det(L G L^\top)_{[1:k]} = \bigl(\prod_{j=1}^k L_{jj}^2\bigr)\det G_{[1:k]}$. Hence $S_1(L G L^\top) = L_{11}^2 G_{11} = L_{11}^2 S_1(G)$ at $k = 1$, and for every $2 \le k \le r$, dividing consecutive leading principal determinants cancels $\prod_{j=1}^{k-1} L_{jj}^2 > 0$ identically:
\[
  S_k(L G L^\top)
  \;=\; \frac{\det(L G L^\top)_{[1:k]}}{\det(L G L^\top)_{[1:k-1]}}
  \;=\; \frac{\bigl(\prod_{j=1}^k L_{jj}^2\bigr)\det G_{[1:k]}}{\bigl(\prod_{j=1}^{k-1} L_{jj}^2\bigr)\det G_{[1:k-1]}}
  \;=\; L_{kk}^2\,S_k(G),
\]
independent of all strictly lower-triangular shear entries $L_{ij}$ ($i > j$; specializing to $k = r = 2$ recovers $S_{\mathrm{fine}}(G') = (1+\gamma)^2 S_{\mathrm{fine}}(G)$). For sequential Schur dominance under $G_2 \succeq_{\mathrm{rel}} \rho\,G_1$ ($G_1 \succ 0, \rho > 0$), $S_1(G_2) = e_1^\top G_2 e_1 \ge \rho\,e_1^\top G_1 e_1 = \rho\,S_1(G_1)$ at $k = 1$, and for each $2 \le k \le r$, letting $u_* := -(G_2)_{[1:k-1]}^{-1}(G_2)_{[1:k-1],k} \in \mathbb{R}^{k-1}$ minimize $(u^\top, 1)(G_2)_{[1:k]}(u^\top, 1)^\top$ and testing the embedded minimizer $z_* := (u_*^\top, 1, 0_{r-k}^\top)^\top \in \mathbb{R}^r$ gives $S_k(G_2) = z_*^\top G_2 z_* \ge \rho\,z_*^\top G_1 z_* \ge \rho\,S_k(G_1)$ (yielding $G_2 \succeq_{\mathrm{Schur}} (\rho, \dots, \rho)\,G_1$, and for $G_2 = A G_1 A^\top + E \succeq_{\mathrm{rel}} (1 - \varepsilon)\bar{G}$ with lower-triangular $A$, $A_{kk} > 0$, yielding $S_k(G_2) \ge (1 - \varepsilon) S_k(\bar{G}) = (1 - \varepsilon) A_{kk}^2 S_k(G_1)$). For the rank-$2$ Loewner threshold, write the rational Gaussian-elimination factorization $G_1 = L_0 D L_0^\top$ with unit lower-triangular $L_0 := \bigl(\begin{smallmatrix} 1 & 0 \\ g_{12}/g_{11} & 1 \end{smallmatrix}\bigr)$ and positive diagonal $D := \mathrm{diag}(d_1, d_2)$ ($d_1 := g_{11} > 0$, $d_2 := S_2(G_1) = g_{22} - g_{12}^2/g_{11} > 0$, zero square roots), and put $\widetilde{A} := L_0^{-1} A L_0 = \bigl(\begin{smallmatrix} 1+\alpha_C & 0 \\ \tilde{\beta} & 1+\gamma_F \end{smallmatrix}\bigr)$ ($\tilde{\beta} := \beta + \frac{g_{12}}{g_{11}}(\gamma_F - \alpha_C)$) with rational squared effective shear $\beta_{\mathrm{eff}}^2 := (d_1/d_2)\tilde{\beta}^2 \ge 0$. Then $A G_1 A^\top - \rho\,G_1 = L_0(\widetilde{A} D \widetilde{A}^\top - \rho D) L_0^\top$, where $\widetilde{A} D \widetilde{A}^\top - \rho D = \bigl(\begin{smallmatrix} d_1((1+\alpha_C)^2 - \rho) & d_1(1+\alpha_C)\tilde{\beta} \\ d_1(1+\alpha_C)\tilde{\beta} & d_1\tilde{\beta}^2 + d_2((1+\gamma_F)^2 - \rho) \end{smallmatrix}\bigr)$ has determinant $d_1 d_2\bigl[\bigl((1+\alpha_C)^2 - \rho\bigr)\bigl((1+\gamma_F)^2 - \rho\bigr) - \rho\beta_{\mathrm{eff}}^2\bigr]$; Sylvester's criterion on $\widetilde{A} D \widetilde{A}^\top - \rho D$ ($d_1, d_2, \rho > 0$) therefore certifies $A G_1 A^\top \succ \rho\,G_1 \iff (1+\alpha_C)^2 > \rho$, $(1+\gamma_F)^2 > \rho$, and $\rho\beta_{\mathrm{eff}}^2 < ((1+\alpha_C)^2 - \rho)((1+\gamma_F)^2 - \rho)$ purely by rational arithmetic. \emph{In Lemma~\ref{lem:ch10-block-schur-transfer}\textup{(1)}--\textup{(2)} (variational general-rank block-Schur transfer):} For any symmetric block metric $G = \bigl(\begin{smallmatrix} G_{CC} & G_{CF} \\ G_{CF}^\top & G_{FF} \end{smallmatrix}\bigr)$ of rank $r = r_C + r_F$ with $G_{CC} \succ 0$, setting $L := \bigl(\begin{smallmatrix} I_{r_C} & 0 \\ G_{CF}^\top G_{CC}^{-1} & I_{r_F} \end{smallmatrix}\bigr)$ and $S_F(G) := G_{FF} - G_{CF}^\top G_{CC}^{-1} G_{CF}$ yields $G = L\,\mathrm{diag}(G_{CC}, S_F(G))\,L^\top$ and $\det G = \det G_{CC}\det S_F(G)$. Evaluating $u^\top G u$ on $u = (w, v)$ gives the limit-free completing-the-square identity
\[
  u^\top G u
  \;=\; (w + G_{CC}^{-1} G_{CF} v)^\top G_{CC}(w + G_{CC}^{-1} G_{CF} v)
        + v^\top S_F(G) v,
\]
so $v^\top S_F(G) v = \min_{w \in \mathbb{R}^{r_C}} (w, v)^\top G(w, v)$ is attained exactly at $w_* = -G_{CC}^{-1} G_{CF} v$ (giving $G \succ 0 \iff G_{CC} \succ 0 \wedge S_F(G) \succ 0$). For any block lower-triangular $A = \bigl(\begin{smallmatrix} A_{CC} & 0 \\ L_{FC} & A_{FF} \end{smallmatrix}\bigr)$ with invertible $A_{CC}, A_{FF}$ and arbitrary shear $L_{FC}$, writing $\bar{G} := A G_1 A^\top$ ($G_1 \succ 0$) and factoring $A L_1 = \bigl(\begin{smallmatrix} I_{r_C} & 0 \\ K & I_{r_F} \end{smallmatrix}\bigr)\mathrm{diag}(A_{CC}, A_{FF})$ ($K := (L_{FC} + A_{FF} G_{1,CF}^\top G_{1,CC}^{-1}) A_{CC}^{-1}$) gives $\bar{G}_{CC} = A_{CC} G_{1,CC} A_{CC}^\top \succ 0$, $S_F(\bar{G}) = A_{FF} S_F(G_1) A_{FF}^\top$ (completely independent of $L_{FC}$), and $\det\bar{G} = (\det A_{CC})^2(\det A_{FF})^2\det G_1$. Whenever a symmetric defect $E$ satisfies $|u^\top E u| \le \varepsilon\,u^\top(A G_1 A^\top) u$ ($0 \le \varepsilon < 1$), $G_2 := \bar{G} + E$ obeys $(1 - \varepsilon)\bar{G} \preceq G_2 \preceq (1 + \varepsilon)\bar{G}$; testing $u = (w, 0)$ yields $G_{2,CC} \succeq_{\mathrm{rel}} (1 - \varepsilon)\bar{G}_{CC} \succ 0$, and testing $u = (w_2, v)$ at $w_2 := -G_{2,CC}^{-1} G_{2,CF} v$ gives
\[
  (1 - \varepsilon)\,v^\top S_F(\bar{G}) v
  \;\le\; (1 - \varepsilon)\,(w_2, v)^\top \bar{G}(w_2, v)
  \;\le\; (w_2, v)^\top G_2(w_2, v)
  \;=\; v^\top S_F(G_2) v,
\]
transferring the bound to both $G_{CC}$ and $S_F(G)$ for general $r = r_C + r_F$ (preserving $G_2 \succ 0$ and chaining transitive gains $(\rho_C(1-\varepsilon), \rho_F(1-\varepsilon))$ with determinant factor $\rho_C^{r_C}\rho_F^{r_F}(1-\varepsilon)^r$). Any nonzero pure Borel shear $A = \bigl(\begin{smallmatrix} I_{r_C} & 0 \\ L_{FC} & I_{r_F} \end{smallmatrix}\bigr)$ on $I_r$ preserves $(G_{CC}, S_F, \det)$ yet breaks full Loewner order at $u = (-L_{FC}^\top e_i, e_i)$ ($u^\top(AA^\top)u = 1 < 1 + \|L_{FC}^\top e_i\|_2^2 = u^\top u$ for any nonzero row $i$, Remark~\ref{rem:ch10-shear-worked}). Concretely at $r = 3$ ($r_C = 2, r_F = 1$) with $A_{CC} = \mathrm{diag}(2, 3)$, $A_{FF} = [5]$, $L_{FC} = [3, 4]$, $G_1 = I_3$, and $E = A\,\mathrm{diag}(-\frac{1}{5}, \frac{1}{5}, -\frac{1}{5})\,A^\top$ ($\varepsilon = \frac{1}{5}$), one has $L_{FC} \neq 0$, $E_{11} = -\frac{4}{5} \neq 0$, $G_2 \succ 0$, relative gains $(\frac{16}{5}, 20)$, and $\det G_2 = \frac{3456}{5} \ge \frac{1024}{5}$.

In Theorem~\ref{prop:ch10-ratchet-metric-algebra}: for~\textup{(1)}, $\mathrm{id}_S = (I_m, (1, \dots, 1), 1)$ is trivial, and composing $\mathcal{F}_{12} = (W_{12}, (\rho_1^{(12)}, \dots, \rho_r^{(12)}), \beta_{12}) : S_1 \to S_2$ with $\mathcal{F}_{23} = (W_{23}, (\rho_1^{(23)}, \dots, \rho_r^{(23)}), \beta_{23}) : S_2 \to S_3$ propagates the pullback as $V_1 = W_{12}^\top V_2 = W_{12}^\top(W_{23}^\top V_3) = (W_{23} W_{12})^\top V_3$, chains sequential Schur-quotient heights componentwise as $S_k(G_{3,\mathrm{coh}}) \ge \rho_k^{(23)} S_k(G_{2,\mathrm{coh}}) \ge \rho_k^{(23)}\rho_k^{(12)} S_k(G_{1,\mathrm{coh}})$ for all $k \in [r]$ ($\rho_k^{(23)}\rho_k^{(12)} > 0$; specializing to $\rho_1\rho_2\,u^\top G_{1,\mathrm{coh}} u \le \rho_2\,u^\top G_{2,\mathrm{coh}} u \le u^\top G_{3,\mathrm{coh}} u$ in the isotropic case), and multiplies the dispersion envelope $\mathcal{E}_\perp(S_3) \le \beta_{23}\,\mathcal{E}_\perp(S_2) \le \beta_{12}\beta_{23}\,\mathcal{E}_\perp(S_1)$ ($\beta_{12}\beta_{23} \ge 0$); for~\textup{(2)}, inducting along any finite chain $S_0 \to S_1 \to \dots \to S_N$ with step gains $\bigl((\rho_{t,1}, \dots, \rho_{t,r}), \beta_t\bigr)$ ($0 \le t < N$) yields $S_k(G_{\mathrm{coh}}(S_N)) \ge \bigl(\prod_{t=0}^{N-1} \rho_{t,k}\bigr) S_k(G_{\mathrm{coh}}(S_0))$ ($\forall\,k \in [r]$), hence $\det G_{\mathrm{coh}}(S_N) \ge \bigl(\prod_{t=0}^{N-1}\prod_{k=1}^r \rho_{t,k}\bigr) \det G_{\mathrm{coh}}(S_0)$ (via $\det G = \prod_{k=1}^r S_k(G)$) and $\mathcal{E}_\perp(S_N) / \det G_{\mathrm{coh}}(S_N) \le \allowbreak \bigl(\prod_{t=0}^{N-1} \beta_t / \prod_{k=1}^r \rho_{t,k}\bigr)\,\mathcal{E}_\perp(S_0) / \det G_{\mathrm{coh}}(S_0)$ (with isotropic volume factor $\prod_{t=0}^{N-1} \rho_t^r$). (Equivalently, in Theorem~\ref{thm:ch10-adjoint-annihilation}\textup{(3)}, any $v \in \widetilde{\mathcal{S}}_{j,\mathrm{coh}}^\perp$ satisfies $Q_j^\top v = 0$ and $(W_{0,j}^\top u)^\top v = 0$ for all $u \in \widetilde{\mathcal{S}}_{j+1,\mathrm{coh}}$ by the backward flag recursion, giving $W_j v = W_{0,j} v \in \widetilde{\mathcal{S}}_{j+1,\mathrm{coh}}^\perp$ and inductively $V_{L+1}^\top(W_L \cdots W_\ell) H_{\ell,\perp} = 0_{r \times r}$ for all $H_{\ell,\perp} \in \widetilde{\mathcal{S}}_{\ell,\mathrm{coh}}^\perp$.)

In Corollary~\ref{cor:ch10-low-rank-specializations}: \textup{(1)}~$\frac{1}{2}\sum_{i,j=1}^m(c_i s_j - c_j s_i)^2 = \|c\|_2^2\|s\|_2^2 - \langle c, s\rangle^2 = \det G(c, s)$; \textup{(2)}~$G' = A G A^\top$ has $g'_{CC} = (1+\alpha)^2 g_{CC}$ and $\det G' = (1+\alpha)^2(1+\gamma)^2\det G$, cancelling $\alpha, \beta$ in $S_{\mathrm{fine}}(G') = (1+\gamma)^2 S_{\mathrm{fine}}(G)$; \textup{(3)}~$G_2 \succeq_{\mathrm{rel}} \rho G_1$ ($G_1 \succ 0, \rho > 0$) gives $g_{2,CC} \ge \rho g_{1,CC} > 0$, while at $u_* = -g_{2,CF}/g_{2,CC}$ we get $S_{\mathrm{fine}}(G_2) = Q_{G_2}(u_*, 1) \ge \rho Q_{G_1}(u_*, 1) \ge \rho S_{\mathrm{fine}}(G_1) > 0$ and $\det G_2 \ge \rho^2\det G_1$, inducting $G(t+1) \succeq_{\mathrm{rel}} \rho_t G(t)$ to $\prod_{t<N}\rho_t$ on $S_{\mathrm{fine}}$ and $2\sum_{t<N}\log\rho_t$ on $\log\det G$; and \textup{(4)}~$(1+\beta_t)/(1+\alpha_t) = 1 - (\alpha_t-\beta_t)/(1+\alpha_t) \le 1 - \delta/(1+\alpha_{\max})$ multiplies across $0 \le t < N$ to $P(N)/C(N) \le \bigl(1 - \delta/(1+\alpha_{\max})\bigr)^N P(0)/C(0)$.

In Lemma~\ref{prop:ch10-universal-twojet-and-primal-dual}: (1) symmetry $\bar{S}_\sigma(u,v) = \bar{S}_\sigma(v,u)$ gives $\bar{S}_{\mathrm{sym},\sigma}(a,-b) = \bar{S}_{\mathrm{sym},\sigma}(a,b)$, $\sigma(a+b)-\sigma(a-b) = 2b\,\bar{S}_{\mathrm{sym},\sigma}(a,b)$, and $\frac{1}{2}(\sigma(a+b)+\sigma(a-b)) = \sigma(a) + \Delta_\sigma^{(2)}(a,b)$ (vanishing at $a=0$ when odd, or inside affine pieces). For~(2), $\sigma(v_1)-\sigma(u_1) = (\bar{s}^+ + \bar{s}^-)(\Delta a + \Delta b)$ and $\sigma(v_2)-\sigma(u_2) = (\bar{s}^+ - \bar{s}^-)(\Delta a - \Delta b)$ split into $\bar{s}^+\Delta b + \bar{s}^-\Delta a$ and $\bar{s}^+\Delta a + \bar{s}^-\Delta b$; using $(x-y)\Delta_\sigma^2[x,y;z] = \bar{S}_\sigma(x,z)-\bar{S}_\sigma(y,z)$ at $u_1-u_2 = 2b$, $v_1-v_2 = 2b^+$ gives
\begin{equation}
4 b \cdot \frac{\Delta_\sigma^2[u_1,u_2;v_1]+\Delta_\sigma^2[u_1,u_2;v_2]}{2}
+ 4 b^+ \cdot \frac{\Delta_\sigma^2[v_1,v_2;u_1]+\Delta_\sigma^2[v_1,v_2;u_2]}{2}
= 2\bigl(\bar{S}_\sigma(u_1,v_1) - \bar{S}_\sigma(u_2,v_2)\bigr),
\end{equation}
dividing by $4$ to~\eqref{eq:universal-twojet-secant-bridge} (giving $|\bar{s}^-| \le L_2(|b|+|b^+|)$ when $|\Delta_\sigma^2| \le L_2$ on the four step triples, and $\bar{s}^- = 0$ when $\{u_i, v_i\}$ and any $u_i = v_i$ $h$-stencils lie on one affine piece). For~(3), $\frac{1}{2}\sum_{i,j}(v_{C,i}v_{F,j}-v_{C,j}v_{F,i})(c_{L,i}s_{L,j}-c_{L,j}s_{L,i}) = \mathcal{A}_L$, Cauchy--Schwarz gives $\mathcal{A}_L^2 \le \det G_v \cdot \det G_L$, and wedge bilinearity cancels $\beta, \beta'$. \hfill$\blacksquare$
\paragraph{Proof of Theorems~\ref{prop:ch10-general-dim-ratchet-and-pinching} and~\ref{prop:ch10-matrix-amgm-and-pinching}.}
In Theorem~\ref{prop:ch10-general-dim-ratchet-and-pinching}: for~(1), any zero-sum update $W^+ = W + \Delta W$ ($\mathbf{1}^\top\Delta W = 0$) preserves $v_{\mathrm{cm}}(W^+) = \frac{1}{\sqrt{C}}(W+\Delta W)^\top\mathbf{1} = v_{\mathrm{cm}}(W)$, and $Q_\perp^\top\mathbf{1} = 0$ gives $Q_\perp^\top R_{\mathrm{unif}} = Q_\perp^\top$. For~(2), lower-triangular $A$ satisfies $(A G A^\top)_{\le k} = A_{\le k} G_{\le k} A_{\le k}^\top$, so $\det(A G A^\top)_{\le k} = (\prod_{i\le k} A_{ii})^2 \det G_{\le k}$, cancelling off-diagonal shears in sequential quotients; for symmetric $G(t+1) \succeq_{\mathrm{rel}} \rho_t G(t)$ ($\rho_t > 0$, $G(0) \succ 0$), positivity $G(t+1) \succ 0$ follows directly from $u^\top G(t+1) u \ge \rho_t u^\top G(t) u > 0$ ($\forall\, u \neq 0$), and variational sequential Schur-height monotonicity (Definition~\ref{def:ch10-sequential-schur} and Lemma~\ref{lem:ch10-block-schur-transfer}\textup{(3)}) gives $S_k(G(t+1)) \ge \rho_t S_k(G(t)) > 0$ for every $1 \le k \le r$; multiplying over $k$ yields $\det G(t+1) = \prod_{k=1}^r S_k(G(t+1)) \ge \rho_t^r \prod_{k=1}^r S_k(G(t)) = \rho_t^r \det G(t)$, telescoping directly to $\det G(N) \ge \bigl(\prod_{t=0}^{N-1} \rho_t^r\bigr)\det G(0)$ (and $\log\det G(N) - \log\det G(0) \ge r\sum_{t=0}^{N-1}\log\rho_t$) with zero matrix inverse square roots. For~(3), Schur projection gives $(\det(V^\top H))^2 \le \det(V^\top V)\det(H^\top H)$, so $\rho_{\mathrm{align}}(V,H) \in [0,1]$ (including the $0/0 \mapsto 0$ convention); $(V R_1, H R_2)$ cancels $(\det R_1)^2(\det R_2)^2$, scalar Dinh $(\lambda V, \lambda^{-1}H)$ is the case $R_1 = \lambda I_r, R_2 = \lambda^{-1}I_r$, whereas neuron-wise diagonal Dinh $(D^{-1}V, DH)$ preserves $(D^{-1}V)^\top(DH) = V^\top H$ in $\det(V^\top H)$ while failing to cancel $D$ in $\det(V^\top D^{-2}V)\det(H^\top D^2 H)$ when $m > r$.

In Theorem~\ref{prop:ch10-matrix-amgm-and-pinching}: (1) for $A, B \succ 0$, rational Gaussian elimination (the symmetric $LDL^\top$ factorization realizing the sequential Schur complements of Definition~\ref{def:ch10-sequential-schur}, constructed inductively by peeling off the last Schur complement $S_r(A) = A_{rr} - b^\top A_{[1:r-1]}^{-1} b > 0$ with zero square roots or spectral decomposition) yields a unit lower-triangular matrix $L_0$ ($(L_0)_{kk} = 1$) and $D = \mathrm{diag}(S_1(A), \dots, S_r(A))$ ($S_k(A) > 0$) such that $A = L_0 D L_0^\top$ and $\det A = \prod_{k=1}^r S_k(A) > 0$ (since $L_0^{-1} A (L_0^{-1})^\top = D$ preserves every sequential Schur height by Lemma~\ref{lem:ch10-block-schur-transfer}\textup{(3)}). Setting $\widetilde{B} := L_0^\top B L_0 \succ 0$ gives $\det\widetilde{B} = \det B = \prod_{k=1}^r S_k(\widetilde{B}) > 0$ and $\widetilde{B}_{kk} \ge S_k(\widetilde{B}) > 0$ (trivially at $k = 1$, and by evaluating $u = 0$ in Definition~\ref{def:ch10-sequential-schur} for $2 \le k \le r$), whence trace cyclicity yields $\tr(AB) = \tr(D\widetilde{B}) = \sum_{k=1}^r S_k(A)\,\widetilde{B}_{kk} \ge \sum_{k=1}^r S_k(A)\,S_k(\widetilde{B})$. Applying Cauchy's purely rational $r$-term AM--GM polynomial inequality $(\sum_{k=1}^r x_k)^r \ge r^r \prod_{k=1}^r x_k$ to $x_k := S_k(A)\,S_k(\widetilde{B}) > 0$ directly gives $(\tr(AB))^r \ge r^r \det A\det B$ (and thus $\tr(AB) \ge r(\det A\det B)^{1/r}$) with zero eigenvalues or matrix square roots. When $\det A\det B = 0$ with $A, B \succeq 0$, pivoted symmetric $LDL^\top$ factorization (permuting any nonzero diagonal entry to the pivot, noting that if all diagonal entries of a PSD matrix vanish then $2 A_{ij} = (e_i + e_j)^\top A(e_i + e_j) \ge 0$ and $-2 A_{ij} = (e_i - e_j)^\top A(e_i - e_j) \ge 0$ force $A = 0$) writes $A = P L_0 D L_0^\top P^\top$ with permutation $P$, unit lower-triangular $L_0$, and $D = \mathrm{diag}(d_1, \dots, d_r)$ ($d_k \ge 0$); setting $\widetilde{B} := L_0^\top P^\top B P L_0 \succeq 0$ gives $\widetilde{B}_{kk} = e_k^\top\widetilde{B}e_k \ge 0$ and $\tr(AB) = \tr(D\widetilde{B}) = \sum_{k=1}^r d_k\widetilde{B}_{kk} \ge 0$ trivially; applying this to $K_L = \tr(M^\top M G_L)$ and $K_k = d_{\min}^2\tr(M^\top D_{k+1} M G_k)$ with $\mathcal{A}_\ell^2 \le \det D_\ell \det G_\ell$ and $(L+1)$-term AM--GM yields~\eqref{eq:matrix-amgm-floor}. For~\textup{(2)}, for any real $p \ge 1$ and radially attenuating, no-overtaking step gains $c_j \ge 1$ ($z_i^2 \le z_j^2 \implies c_j \le c_i$ and $(c_i z_i)^2 \le (c_j z_j)^2$), set $X_j := z_j^2$, $g_j := c_j^2$, $X_j^+ := g_j X_j = (z_j^+)^2$, $S_1 := \sum_k X_k > 0$, and $T_1 := \sum_k X_k^+ \ge S_1 > 0$. Chebyshev's finite-sum pairing $2\bigl(S_1\sum_i (X_i^+)^p - T_1\sum_i X_i(X_i^+)^{p-1}\bigr) = \sum_{i,j} X_i X_j(g_i - g_j)((X_i^+)^{p-1} - (X_j^+)^{p-1}) \le 0$ (since $x \mapsto x^{p-1}$ is nondecreasing on $[0,\infty)$ for real $p \ge 1$, with $0^0 := 1$ at $p = 1$) combined with Young's inequality $p u v^{p-1} \le u^p + (p-1)v^p$ (immediate from weighted AM--GM $a^{1/p} b^{(p-1)/p} \le \frac{1}{p}a + \frac{p-1}{p}b$ for all real $p > 1$, trivial at $p = 1$) at $u = T_1 X_i$, $v = S_1 X_i^+$ yields $p S_1^p\sum_i (X_i^+)^p \le T_1^p\sum_i X_i^p + (p-1)S_1^p\sum_i (X_i^+)^p$, proving $\sum_j (z_j^+)^{2p}/T_1^p \le \sum_j z_j^{2p}/S_1^p$ and $\|z^+\|_{2p}/\|z^+\|_2 \le \|z\|_{2p}/\|z\|_2$. At $p = 2$, $\mathrm{IPR}_4$ contraction satisfies the explicit finite-sum identity
\begin{equation}
\Bigl(\sum_{j=1}^m (z_j^+)^4\Bigr) S_1^2 - \Bigl(\sum_{j=1}^m z_j^4\Bigr) T_1^2 \;=\; \frac{1}{2}\sum_{i,j=1}^m X_i X_j(g_i - g_j)\bigl(S_1(X_i^+ - X_j^+) + T_1(X_i - X_j)\bigr) \;\le\; 0.
\end{equation}
For~\textup{(3)}, $w_i \ge w_{\mathrm{act}} > 0$ on $I_{\mathrm{act}}$ gives $C(z^+) = \sum_{i \in I_{\mathrm{act}}}(1 + \alpha w_i)^2 z_i^2 \ge (1 + \alpha w_{\mathrm{act}})^2 C(z)$, while $0 \le w_i \le w_{\mathrm{tail}}$ on $I_{\mathrm{tail}}$ gives $P(z^+) \le (1 + \alpha w_{\mathrm{tail}})^2 P(z)$, whence dividing (for $C(z) > 0$) yields $P(z^+)/C(z^+) \le \bigl(\frac{1 + \alpha w_{\mathrm{tail}}}{1 + \alpha w_{\mathrm{act}}}\bigr)^2 P(z)/C(z)$. For~\textup{(4)}, for arbitrary $\alpha \ge 0$ and $0 \le w_{\mathrm{tail}} \le w_{\mathrm{act}}$ on $\{|z_j| \le R_{\mathrm{act}}\} \cup \{|z_j| \ge R_{\mathrm{tail}}\}$ ($0 \le R_{\mathrm{act}} < R_{\mathrm{tail}}$), piecewise weights $w_j = w_{\mathrm{act}}$ on $|z_j| \le R_{\mathrm{act}}$ and $w_j = w_{\mathrm{tail}}$ on $|z_j| \ge R_{\mathrm{tail}}$ obeying $(1 + \alpha w_{\mathrm{act}})R_{\mathrm{act}} \le (1 + \alpha w_{\mathrm{tail}})R_{\mathrm{tail}}$ give gains $c_j := 1 + \alpha w_j \ge 1$ satisfying $|z_i| \le |z_j| \implies c_j \le c_i$ and $|c_i z_i| \le |c_j z_j|$ across zones, so~\textup{(2)} yields $\mathrm{IPR}_4(z^+) \le \mathrm{IPR}_4(z)$ and contraction of every normalized $2p$-moment (real $p \ge 1$); in particular, every jet-mother function $\sigma \in \JMk{k}$ ($k \ge 2$) with $Z_{\mathrm{tail}} \le R_{\mathrm{tail}}$ and $\varphi_{\mathrm{tail}}(R_{\mathrm{tail}}) \le \kappa_k$ unconditionally instantiates~\textup{(3)} (two-zone $P/C$ cone contraction) with $(w_{\mathrm{act}}, w_{\mathrm{tail}}) = (\kappa_k, \varphi_{\mathrm{tail}}(R_{\mathrm{tail}}))$, whereas instantiating~\textup{(4)} ($\mathrm{IPR}_4$ pinching) additionally requires piecewise-constant two-zone weights ($w_j = w_{\mathrm{act}}$ on $|z_j| \le R_{\mathrm{act}}$ and $w_j = w_{\mathrm{tail}}$ on $|z_j| \ge R_{\mathrm{tail}}$), an empty annulus $\{j : R_{\mathrm{act}} < |z_j| < R_{\mathrm{tail}}\} = \emptyset$, and the no-overtaking condition $(1 + \alpha\kappa_k)R_{\mathrm{act}} \le (1 + \alpha\varphi_{\mathrm{tail}}(R_{\mathrm{tail}}))R_{\mathrm{tail}}$. \hfill$\blacksquare$

\paragraph{Proof of Theorems~\ref{thm:ch10-coupled-bonding-holonomy} and~\ref{thm:ch12-holonomy-saddle-escape}.}
In Theorem~\ref{thm:ch10-coupled-bonding-holonomy}: for~\textup{(1)}, when $m < r$, $\operatorname{rank}(C), \operatorname{rank}(V) \le m < r$ yields nonzero $u \in \ker C$ and $v \in \ker V$, whence $G_C u = (V^\top C)u = 0$ and $G_V v = 0$, forcing $\det G_C = \det G_V = \det(V^\top C) = \rho_{\mathrm{align}}(V, C) = 0$. For~\textup{(3)}, when $m \ge r$ and $M = I_r$ ($\eta \in (0, 1)$), $U' = C' + V' = (1 + \eta)U$ and $W' = C' - V' = (1 - \eta)W$ induct to $(U_t, W_t) = ((1 + \eta)^t U_0,\, (1 - \eta)^t W_0)$. At $t = 1$, exact orthogonality $V_0^\top C_0 = 0$ ($C_0^\top V_0 = 0$) gives $V_1^\top C_1 = \eta(G_{C_0} + G_{V_0}) = \eta U_0^\top U_0$ (already symmetric, so $\Sym(V_1^\top C_1) = V_1^\top C_1 \succ 0$ whenever $U_0^\top U_0 \succ 0$, alongside $G_{C_1} = G_{C_0} + \eta^2 G_{V_0} \succeq \eta^2(G_{C_0} + G_{V_0}) \succ 0$ and $G_{V_1} \succ 0$). More generally, under $\mu_U I_r \preceq U_0^\top U_0 \preceq M_U I_r$ ($M_U := \|U_0^\top U_0\|_{\mathrm{op}} \ge \mu_U > 0$) and $W_0^\top W_0 \preceq M_W I_r$ ($M_W := \|W_0^\top W_0\|_{\mathrm{op}} \ge 0$), choose $T \ge 1$ with $T > \frac{2 M_W}{\eta \mu_U}$; for every $t \ge T$, Bernoulli's inequality gives $(1 - \eta)^{2t} M_W \le M_W < \frac{1}{2}\eta\mu_U t \le \frac{1}{4}(1 + \eta)^{2t}\mu_U$. Writing $A_t := (1 + \eta)^t U_0$ and $B_t := (1 - \eta)^t W_0$ ($C_t = \frac{1}{2}(A_t + B_t)$, $V_t = \frac{1}{2}(A_t - B_t)$), the identity $\|(A_t \pm B_t)u\|_2^2 - \frac{1}{4}\|A_t u\|_2^2 = 2\|\frac{1}{2}A_t u \pm B_t u\|_2^2 + (\frac{1}{4}\|A_t u\|_2^2 - \|B_t u\|_2^2) \ge 0$ ($\forall\, u \in \mathbb{R}^r$) yields $G_{C_t}, G_{V_t} \succeq \frac{1}{16}(1 + \eta)^{2t}\mu_U I_r \succ 0$, while $G_{C_t} + G_{V_t} = \frac{1}{2}(A_t^\top A_t + B_t^\top B_t) \preceq \frac{5}{8}(1 + \eta)^{2t} M_U I_r$ bounds $G_{C_t}, G_{V_t} \preceq \frac{5}{8}(1 + \eta)^{2t} M_U I_r$. Simultaneously, polarization gives $S_t := \Sym(V_t^\top C_t) = \frac{1}{4}(A_t^\top A_t - B_t^\top B_t) \succeq \frac{3}{16}(1 + \eta)^{2t}\mu_U I_r \succ 0$; splitting $F_t := V_t^\top C_t = S_t + K_t$ ($K_t^\top = -K_t$, $S_t^\top = S_t \succ 0$), direct rational conjugation by $S_t^{-1}$ gives $F_t^\top S_t^{-1} F_t = (S_t - K_t) S_t^{-1}(S_t + K_t) = S_t + K_t^\top S_t^{-1} K_t \succeq S_t \succ 0$ (since $-K_t S_t^{-1} S_t + S_t S_t^{-1} K_t = 0$ and $u^\top(K_t^\top S_t^{-1} K_t) u = (K_t u)^\top S_t^{-1}(K_t u) \ge 0$), and sequential Schur monotonicity (Lemma~\ref{lem:ch10-block-schur-transfer}\textup{(3)}, $A \succeq B \succ 0 \implies S_k(A) \ge S_k(B) > 0 \implies \det A \ge \det B$) yields $(\det F_t)^2 / \det S_t = \det(F_t^\top S_t^{-1} F_t) \ge \det S_t$, hence $(\det F_t)^2 \ge (\det S_t)^2 \ge (\frac{3}{16}(1 + \eta)^{2t}\mu_U)^{2r}$ (with zero matrix inverse square roots) and $\rho_{\mathrm{align}}(V_t, C_t) \ge (\frac{3\mu_U}{10 M_U})^{2r} =: \rho_0 > 0$ for all $t \ge T$. In Theorem~\ref{thm:ch12-holonomy-saddle-escape}: for~\textup{(1)}, at $U_0 = 0$ ($V_0 = -C_0$), $M = S = S^\top$ preserves $U' = U(I_r + \eta S) = 0$, trapping $U_t = 0$ ($\forall\, t \ge 0$). For~\textup{(2)}, $M_1 = S + K$ ($M_1^\top = S - K$) and $M_2 = S - K$ ($M_2^\top = S + K$) give $C_1 = C_0(I_r - \eta(S - K))$, $V_1 = C_0(-I_r + \eta(S + K))$, $U_1 = 2\eta C_0 K$, $W_1 = 2 C_0(I_r - \eta S)$, and $U_2 = U_1 + \eta(U_1 S - W_1 K) = 2\eta^2 C_0(S K + K S)$; if $S K + K S = 0$, then $2\tr(K^\top S K) = \tr(K^\top(S K + K S)) = 0$ with $S \succ 0$ forces $K = 0$, contradicting $K \neq 0$, and $C_0^\top C_0 \succ 0$ prevents $S K + K S \in \ker C_0$, giving $U_2 \neq 0$. For~\textup{(3)}, for odd $r \ge 3$, skew symmetry $(S K + K S)^\top = -(S K + K S)$ forces $\det(S K + K S) = (-1)^r\det(S K + K S) = 0$ (so one skew direction achieves rank $\le r - 1$). Using the rational factorization $S = L D L^\top \succ 0$ ($L$ unit lower-triangular, $D = \mathrm{diag}(S_1(S), \dots, S_r(S))$ with $S_k(S) > 0$, Theorem~\ref{prop:ch10-matrix-amgm-and-pinching}\textup{(1)}), the linear Lyapunov skew operator $\mathcal{L}_S : \Skew(r) \to \Skew(r)$, $\mathcal{L}_S(K) := S K + K S$, preserves skew symmetry ($(SK + KS)^\top = K^\top S^\top + S^\top K^\top = -(SK + KS)$) and has trivial kernel: $\mathcal{L}_S(K) = 0$ implies $0 = \tr(K^\top(SK + KS)) = 2\,\tr((L^\top K)^\top D(L^\top K))$ (since $\tr(K^\top K S) = \tr(K S K^\top) = \tr(K^\top S K)$), so positivity of every $S_k(S)$ forces $L^\top K = 0$ and hence $K = 0$. Since $\dim\Skew(r) = \binom{r}{2} < \infty$, $\mathcal{L}_S$ is bijective and solvable by pure rational Gaussian elimination. For odd $r = 2m + 1 \ge 3$, define the standard tridiagonal skew pair $A_1^{(0)} := \sum_{j=1}^{(r-1)/2}(e_{2j-1}e_{2j}^\top - e_{2j}e_{2j-1}^\top)$ and $A_2^{(0)} := \sum_{j=1}^{(r-1)/2}(e_{2j}e_{2j+1}^\top - e_{2j+1}e_{2j}^\top)$ (disjoint $2 \times 2$ blocks inside each $A_i^{(0)}$), and solve $\mathcal{L}_S(K_i) = A_i^{(0)}$ ($i = 1, 2$) rationally so $A_i := S K_i + K_i S = A_i^{(0)}$. Then $(A_1^{(0)})^\top A_1^{(0)} = \mathrm{diag}(1, \dots, 1, 0)$ and $(A_2^{(0)})^\top A_2^{(0)} = \mathrm{diag}(0, 1, \dots, 1)$, so $A_1^\top A_1 + A_2^\top A_2 = \mathrm{diag}(1, 2, \dots, 2, 1) \succeq I_r$ (giving $\ker A_1 = \mathrm{span}\{e_r\}$, $\ker A_2 = \mathrm{span}\{e_1\}$, $\ker A_1 \cap \ker A_2 = \{0\}$, and explicit coercivity constant $\mu_A = 1$ with zero spectral diagonalization or unit-sphere compactness). Because $C_0^\top C_0 \succ 0$, every nonzero $v \in \mathbb{R}^r$ obeys $v^\top(U_2^{(1)\top}U_2^{(1)} + U_2^{(2)\top}U_2^{(2)})v = 4\eta^4(\|C_0 A_1 v\|_2^2 + \|C_0 A_2 v\|_2^2) > 0$, giving $U_2^{(1)\top}U_2^{(1)} + U_2^{(2)\top}U_2^{(2)} \succ 0$ and full-rank bilateral cone entry. (For even $r \ge 2$, solving $\mathcal{L}_S(K) = A^{(0)} := \sum_{j=1}^{r/2}(e_{2j-1}e_{2j}^\top - e_{2j}e_{2j-1}^\top)$ rationally yields $\det(SK + KS) = \det A^{(0)} = 1 > 0$ and $(A^{(0)})^\top A^{(0)} = I_r$ directly, so taking $(K_1, K_2) = (K, \frac{1}{2}K)$ gives $A_1^\top A_1 + A_2^\top A_2 = \frac{5}{4} I_r \succeq I_r$, again with $\mu_A = 1$ and $K_1, K_2, K_3$ all nonzero. For general $r \ge 2$---and in particular odd $r \ge 3$---form the unbiased $3$-batch cycle $(B_1, B_2, B_3) := (S + K_1, S + K_2, S - K_1 - K_2)$ with $B_1 + B_2 + B_3 = 3S$, and write $A_i := S K_i + K_i S$ ($i = 1, 2$), $K_3 := -K_1 - K_2$ ($K_3^\top = -K_3$), and $A_3 := S K_3 + K_3 S = -(A_1 + A_2)$. For any two skew perturbations $K_a, K_b$ from the dead saddle $V_0 = -C_0$, applying $M_a = S + K_a$ then $M_b = S + K_b$ gives $U_a = 2\eta C_0 K_a$, $W_a = 2 C_0(I_r - \eta S)$, and $U_{ab} = U_a + \eta(U_a S + W_a K_b) = 2\eta C_0(K_a + K_b) + 2\eta^2 C_0(K_a S - S K_b)$, so the exact two-step ordering commutator is $H_{ab} := U_{ab} - U_{ba} = 2\eta^2 C_0(A_a - A_b)$ with zero higher-order remainder. Evaluating on $(B_1, B_2, B_3)$ gives
\[
  H_{12} \;=\; 2\eta^2 C_0(A_1 - A_2),
  \qquad
  H_{23} \;=\; 2\eta^2 C_0(A_1 + 2 A_2),
  \qquad
  H_{31} \;=\; -2\eta^2 C_0(2 A_1 + A_2).
\]
For the constructed pairs $(K_1, K_2)$ above, $A_1^\top A_1 + A_2^\top A_2 \succeq I_r$ holds explicitly with $\mu_A = 1$ (and for any general $M \succ 0$---such as $A_1^\top A_1 + A_2^\top A_2 \succ 0$ from arbitrary $\ker A_1 \cap \ker A_2 = \{0\}$, or $G_{C_0} = C_0^\top C_0 \succ 0$---extending any $v_1 := v \neq 0$ by unnormalized Gram--Schmidt to $U = [v_1, \dots, v_r]$ with $U^\top U = \mathrm{diag}(d_1, \dots, d_r)$, $d_k = \|v_k\|_2^2 > 0$, and applying sequential Schur heights to $\widetilde{M} := U^\top M U$ gives $S_1(\widetilde{M}) = v^\top M v$ and $0 < S_k(\widetilde{M}) \le v_k^\top M v_k \le (\tr M)\,d_k$ from $(\tr M)^{-1} M \preceq I_r$, yielding the explicit rational floor $M \succeq \frac{\det M}{(\tr M)^{r-1}} I_r$ with zero spectral decomposition or unit-sphere compactness, and thus explicit rational $\mu_A, \mu_C > 0$). Writing $a := C_0 A_1 v$ and $b := C_0 A_2 v$ for any $v \in \mathbb{R}^r$, the two-pair bonding Gram $G_{\mathrm{pairs}} := U_2^{(1)\top} U_2^{(1)} + U_2^{(2)\top} U_2^{(2)}$ obeys
\[
  v^\top G_{\mathrm{pairs}} v
  \;=\; 4\eta^4\sum_{i=1}^m(a_i^2 + b_i^2)
  \;=\; 4\eta^4\bigl((A_1 v)^\top G_{C_0}(A_1 v) + (A_2 v)^\top G_{C_0}(A_2 v)\bigr)
  \;\ge\; 4\eta^4\mu_C\mu_A\|v\|_2^2.
\]
For the cumulative cyclic commutator Gram $G_{\mathrm{cycle}} := H_{12}^\top H_{12} + H_{23}^\top H_{23} + H_{31}^\top H_{31}$, expanding componentwise gives $(a_i - b_i)^2 + (a_i + 2b_i)^2 + (-(2a_i + b_i))^2 = 6a_i^2 + 6a_i b_i + 6b_i^2 = 3(a_i^2 + b_i^2) + 3(a_i + b_i)^2 \ge 3(a_i^2 + b_i^2)$, whence
\[
  v^\top G_{\mathrm{cycle}} v
  \;=\; 4\eta^4\sum_{i=1}^m\bigl((a_i - b_i)^2 + (a_i + 2b_i)^2 + (-(2a_i + b_i))^2\bigr)
  \;\ge\; 3\,v^\top G_{\mathrm{pairs}} v
  \;\ge\; 12\eta^4\mu_C\mu_A\|v\|_2^2.
\]
Thus $G_{\mathrm{pairs}} \succeq 4\eta^4\mu_C\mu_A I_r \succ 0$ and $G_{\mathrm{cycle}} \succeq 12\eta^4\mu_C\mu_A I_r \succ 0$ (with determinant floors $(4\eta^4\mu_C\mu_A)^r$ and $(12\eta^4\mu_C\mu_A)^r$), certifying full-rank escape for every odd $r \ge 3$; concretely, at $r = 3$, $S = I_3$, $K_1 = E_{12} - E_{21}$, and $K_2 = E_{23} - E_{32}$, both single-pair anticommutators $A_i = 2K_i$ are singular yet $A_1^\top A_1 + A_2^\top A_2 = \mathrm{diag}(4, 8, 4) \succ 0$ ($\mu_A = 4$, determinant $128$).) \emph{Theorem~\ref{thm:ch10-coupled-bonding-holonomy}\textup{(2)} (partial-rank $1$-step Schur characterization and $r = 2$ witnesses):} Under $(C_1, V_1) = (C_0 + \eta V_0, V_0 + \eta C_0)$ ($\eta > 0$), exact expansion gives $P_1 := V_1^\top C_1 = P_0 + \eta(C_0^\top C_0 + V_0^\top V_0) + \eta^2 P_0^\top$ ($P_0 := V_0^\top C_0$), right-equivariant as $Q^\top P_1 Q$ under $(C_0 Q, V_0 Q)$. Whenever $(C_0 + V_0)^\top(C_0 + V_0) \succ 0$, $P_0 \neq 0$, and $\det P_0 = 0$, choose an invertible basis change $Q \in \mathbb{R}^{r \times (p+q)}$ ($p, q \ge 1$, $p + q = r$) whose trailing $q$ columns span $\ker P_0$, partitioning $C_0 Q = [C_R, C_K]$ and $V_0 Q = [V_R, V_K]$ with $V_R^\top C_K = 0$ and $V_K^\top C_K = 0$ (hence $C_K^\top V_R = 0$ and $C_K^\top V_K = 0$). Then $Q^\top P_1 Q = \bigl(\begin{smallmatrix} P_{1,RR} & P_{1,RK} \\ P_{1,KR} & P_{1,KK} \end{smallmatrix}\bigr)$ with $P_{1,RR} = V_R^\top C_R + \eta(C_R^\top C_R + V_R^\top V_R) + \eta^2 C_R^\top V_R$, $P_{1,RK} = \eta(C_R^\top C_K + V_R^\top V_K) + \eta^2 C_R^\top V_K$, $P_{1,KR} = V_K^\top C_R + \eta(C_K^\top C_R + V_K^\top V_R)$, and $P_{1,KK} = \eta(C_K^\top C_K + V_K^\top V_K)$. By the parallelogram law, $2(C_K^\top C_K + V_K^\top V_K) = (C_K + V_K)^\top(C_K + V_K) + (C_K - V_K)^\top(C_K - V_K) \succeq (C_K + V_K)^\top(C_K + V_K) \succ 0$ (inherited from $(C_0 + V_0)Q$), so $P_{1,KK} \succ 0$ and $\det P_{1,KK} > 0$. Block Schur factorization $(\det Q)^2\det P_1 = \det P_{1,KK}\det(P_{1,RR} - P_{1,RK} P_{1,KK}^{-1} P_{1,KR})$ yields the exact coordinate-free iff
\[
  \det(V_1^\top C_1) \neq 0
  \;\Longleftrightarrow\;
  \det\bigl(P_{1,RR} - P_{1,RK} P_{1,KK}^{-1} P_{1,KR}\bigr) \neq 0
\]
(simplifying to $\det P_{1,RR} \neq 0$ when $P_{1,RK} = 0$ or $P_{1,KR} = 0$). Two explicit $r = 2$ witnesses separate the two cases: (i)~for any $\eta > 0$, $\eta \neq 1$, $C_0(\eta) = \bigl(\begin{smallmatrix} 1+\eta^2 & 0 \\ 0 & 0 \\ 0 & 1 \\ 0 & 0 \end{smallmatrix}\bigr)$ and $V_0(\eta) = \bigl(\begin{smallmatrix} -2\eta & 0 \\ 1-\eta^2 & 0 \\ 0 & 0 \\ 0 & 1 \end{smallmatrix}\bigr)$ yield $P_0 = \mathrm{diag}(-2\eta(1+\eta^2), 0)$ and PD Grams for $C_0, V_0, C_0 + V_0, C_1, V_1$, yet $P_1 = \mathrm{diag}(0, 2\eta)$ stays singular ($\rho_{\mathrm{align}} = 0$); (ii)~at $\eta = \frac{1}{2}$, the $3 \times 2$ rescue witness $C_0 = \bigl(\begin{smallmatrix} 5 & 0 \\ 0 & 1 \\ 3 & 0 \end{smallmatrix}\bigr)$, $V_0 = \bigl(\begin{smallmatrix} -4 & 0 \\ 0 & 0 \\ 0 & 1 \end{smallmatrix}\bigr)$ gives $P_0 = \bigl(\begin{smallmatrix} -20 & 0 \\ 3 & 0 \end{smallmatrix}\bigr)$ ($\det P_0 = 0, P_0 \neq 0$), $(C_0 + V_0)^\top(C_0 + V_0) = \bigl(\begin{smallmatrix} 10 & 3 \\ 3 & 2 \end{smallmatrix}\bigr) \succ 0$, and $P_1 = \bigl(\begin{smallmatrix} 0 & 3/4 \\ 3 & 1 \end{smallmatrix}\bigr)$ with $(P_1)_{11} = 0$, yet off-kernel coupling produces $\det P_1 = -\frac{9}{4} \neq 0$ in one step. \hfill$\blacksquare$

\paragraph{Proof of Supporting Lemmas~\ref{prop:ch10-contrast-dichotomy} and~\ref{prop:ch10-energy-ceiling-and-dissipation}.}
In Lemma~\ref{prop:ch10-contrast-dichotomy}, $(e_{\mathrm{cm}}, e_{\mathrm{coarse}}, e_{\mathrm{fine}})$ is orthonormal in $\mathbb{R}^3$. For~(1), $\sum_{c=0}^2 r_c = 0$ makes $(W_{L+1} + \eta r h^\top)^\top e_{\mathrm{cm}} = W_{L+1}^\top e_{\mathrm{cm}}$. For~(2), $q_+ u_+^\top + q_- u_-^\top = \frac{1}{2}(p_1 + p_2)(h_1 + h_2)^\top + \frac{1}{2}(p_1 - p_2)(h_1 - h_2)^\top = p_1 h_1^\top + p_2 h_2^\top$. For~(3), at $p = (\frac{1}{3}, \frac{1}{3}, \frac{1}{3})$, $r^{(a)} = e_a - p$ has $(\langle e_{\mathrm{coarse}}, r^{(a)}\rangle)_{a=0}^2 = (\frac{2}{\sqrt{6}}, -\frac{1}{\sqrt{6}}, -\frac{1}{\sqrt{6}})$ and $(\langle e_{\mathrm{fine}}, r^{(a)}\rangle)_{a=0}^2 = (0, \frac{1}{\sqrt{2}}, -\frac{1}{\sqrt{2}})$, projecting $\sum_{a=0}^2 r^{(a)} h_L(x_a)^\top$ onto $c_L^\top, s_L^\top$ with coefficient $1$ ($\frac{1}{3}$ averaged).

In Lemma~\ref{prop:ch10-energy-ceiling-and-dissipation}, telescoping $W(t+1) - W(t) = -\eta g(t)$ gives $W(N) - W(0) = -\eta\sum_{t=0}^{N-1} g(t)$; Cauchy--Schwarz $\|\sum_{t<N} g(t)\|_2^2 \le N\sum_{t<N}\|g(t)\|_2^2$ times $\eta^2/N$ gives~(2). For~(1), telescoping $L(t+1) - L(t) \le -\eta\|g(t)\|_2^2 + \mathrm{err}(t)$ ($L(N) \ge 0$) gives $\eta\sum_{t<N}\|g(t)\|_2^2 \le L(0) + \sum_{t<N}\mathrm{err}(t)$, which via~(2) bounds $\|W(N) - W(0)\|_2^2 \le \eta N(L(0) + \sum_{t<N}\mathrm{err}(t))$. \hfill$\blacksquare$

\begin{proposition}[Simplex Residual Quenching and Crossover Margin]\label{prop:ch13-simplex-crossover}
On the $C$-simplex ($C \ge 2$, $p_c := e^{f_c}/\sum_{j=1}^C e^{f_j}$, $r_{\mathrm{cl}} := \|p - e_y\|_2$), if $f_y - f_c \ge M \ge 0$ for all $c \neq y$, then $1 - p_y \le (C - 1)e^{-M}$ and $r_{\mathrm{cl}} \le \sqrt{2}(1 - p_y) \le \sqrt{2}(C - 1)e^{-M}$. Under $\theta_{\mathrm{coh}} \le \bar{K}_{\mathrm{cl}}\eta(w_{\mathrm{cl}}/C)r_{\mathrm{cl}}$ and $\theta_{\mathrm{trans}} \ge \underline{K}_{\mathrm{priv}}\eta\rho_{\mathrm{noise}} r_{\mathrm{priv},\min}$ ($\bar{K}_{\mathrm{cl}}, w_{\mathrm{cl}}, \underline{K}_{\mathrm{priv}}, \rho_{\mathrm{noise}}, r_{\mathrm{priv},\min}, \eta > 0$), $\theta_{\mathrm{coh}} < \theta_{\mathrm{trans}}$ holds whenever
\begin{equation}\label{eq:jet-relativity-horizon-only}
  M \;>\; M_{\mathrm{cross}}(\rho_{\mathrm{noise}}, C) \;:=\; \log\!\left(\frac{\sqrt{2}\,(C - 1)\,\bar{K}_{\mathrm{cl}}\,w_{\mathrm{cl}}}{C\,\underline{K}_{\mathrm{priv}}\,\rho_{\mathrm{noise}}\,r_{\mathrm{priv},\min}}\right).
\end{equation}
\end{proposition}

\begin{proposition}[Exponential-Margin Witnesses versus Quadratic Reverse-Pull]\label{prop:ch13-exponential-vs-quadratic}
With zero step cap or subdivision under Definition~\ref{def:bregman-margin-loss-class}:
\begin{enumerate}[label=\textup{(\arabic*)},leftmargin=2.2em,itemsep=1pt]
  \item \emph{Scalar logistic witness:} $\ell_\beta(z_0) := \log(1 + e^{-\beta z_0})$ ($\beta > 0$, $\mathrm{margin}(z) = z_0$) satisfies~\textup{(i)--(iii)} with $L_{\mathrm{smooth}} = \beta^2$, $\psi_{\mathrm{quench}}(m) := \beta^2 e^{-2\beta m}$, and $M_* = \frac{1}{2\beta}\log(\beta^2/\varepsilon_{\mathrm{cap}})$ ($\forall\varepsilon_{\mathrm{cap}} > 0$).
  \item \emph{$K$-way log-sum-exp:} $\mathcal{L}_{\tau, k_0}(s) := \log\sum_{k=1}^K e^{s_k/\tau} - s_{k_0}/\tau$ ($K \ge 2, \tau > 0$, $\mathrm{margin}(s) := \min_{k \neq k_0}(s_{k_0} - s_k)$) satisfies~\textup{(i)--(iii)} with $L_{\mathrm{smooth}} = 2/\tau^2$, $\psi_{\mathrm{quench}}(m) := \frac{2}{\tau^2}(K - 1)^2 e^{-2m/\tau}$, and $M_* = \frac{\tau}{2}\log\bigl(\frac{2(K - 1)^2}{\tau^2\varepsilon_{\mathrm{cap}}}\bigr)$ ($\forall\varepsilon_{\mathrm{cap}} > 0$).
  \item \emph{Quadratic counter-witness:} $\mathcal{L}_{\mathrm{quad}}(z) := \frac{1}{2}(z_0 - 1)^2$ satisfies~\textup{(i)--(ii)} with $L_{\mathrm{smooth}} = 1$, yet refutes~\textup{(iii)} for every $(\varepsilon_{\mathrm{cap}}, M_{\mathrm{cap}}) \in \mathbb{R}_{>0} \times \mathbb{R}$ and non-increasing $\psi_{\mathrm{quench}}$.
\end{enumerate}
\end{proposition}

\paragraph{Proof of Theorem~\ref{prop:ch10-bilateral-cones-horizon}, Proposition~\ref{prop:ch13-simplex-crossover}, Theorem~\ref{thm:ch10-bregman-margin-loss}, Proposition~\ref{prop:ch13-exponential-vs-quadratic}, and Supporting Lemma~\ref{thm:ch10-schur-active-coercivity}.}
In Theorem~\ref{prop:ch10-bilateral-cones-horizon}, Loewner propagation feeds $\det G_\ell, \det D_\ell$ into~\eqref{eq:matrix-amgm-floor}; in Proposition~\ref{prop:ch13-simplex-crossover}, $f_y - f_c \ge M$ yields $1 - p_y \le (C - 1)e^{-M}$, and $\|p - e_y\|_2^2 = (1 - p_y)^2 + \sum_{c \neq y} p_c^2 \le (1 - p_y)^2 + (\sum_{c \neq y} p_c)^2 = 2(1 - p_y)^2$ yields $\|p - e_y\|_2 \le \sqrt{2}(1 - p_y) \le \sqrt{2}(C - 1)e^{-M}$ ($1 - p_y \ge \frac{1}{2}$ if $\max_{c\neq y} f_c \ge f_y$), comparing $\bar{K}_{\mathrm{cl}}\frac{w_{\mathrm{cl}}}{C}\sqrt{2}(C-1)e^{-M}$ against $\underline{K}_{\mathrm{priv}}\rho_{\mathrm{noise}} r_{\mathrm{priv},\min}$ to give~\eqref{eq:jet-relativity-horizon-only}.

In Lemma~\ref{thm:ch10-schur-active-coercivity}: (1) $C_1^\top C_{2\perp 1} = 0$, $C_{2\perp 1}^\top C_{2\perp 1} = G_{2|1}$, and block congruence $[C_1, C_2] = [C_1, C_{2\perp 1}]\bigl(\begin{smallmatrix} I_{r_1} & G_{11}^{-1}C_1^\top C_2 \\ 0 & I_{r_2} \end{smallmatrix}\bigr)$ give $\det([C_1, C_2]^\top[C_1, C_2]) = \det G_{11}\det G_{2|1}$, while $(\mathrm{col}\,C_1')^\perp = (\mathrm{col}\,C_1)^\perp$ annihilates $C_1 S$ to yield $C'_{2\perp 1} = C_{2\perp 1} A_2$ and $G'_{2|1} = A_2^\top G_{2|1} A_2$. For~(2), $m < N$ gives $\ker H^\top \neq \{0\}$ and $\det(HH^\top) = 0$. Setting $P_{\mathrm{act}} := U^\top H$ and $H_\perp := (I - U U^\top)H$ gives $H_\perp^\top U = 0$, $H_\perp^\top R = H_\perp^\top(I - U U^\top)R$, and $H^\top R = P_{\mathrm{act}}^\top(U^\top R) + H_\perp^\top(I - U U^\top)R$. By $U^\top U = I_{r_{\mathrm{task}}}$, $\|U^\top R\|_F^2 = \|R\|_F^2 - \|(I - U U^\top)R\|_F^2 \ge \varepsilon_{\mathrm{res}} - \varepsilon_{\mathrm{tail}}$, so $\|P_{\mathrm{act}}^\top(U^\top R)\|_F^2 \ge \mu_{\mathrm{act}}(\varepsilon_{\mathrm{res}} - \varepsilon_{\mathrm{tail}})$ while $\|H_\perp^\top(I - U U^\top)R\|_F^2 \le \delta_{\mathrm{leak}}^2\varepsilon_{\mathrm{tail}} \le \theta_{\mathrm{leak}}^2\|P_{\mathrm{act}}^\top(U^\top R)\|_F^2$; reverse triangle inequality yields $\|H^\top R\|_F \ge (1 - \theta_{\mathrm{leak}})\|P_{\mathrm{act}}^\top(U^\top R)\|_F$, giving $\|H^\top R\|_F^2 \ge c_{\mathrm{act}} > 0$. With $\langle R, H H^\top R\rangle_F = \|H^\top R\|_F^2$, $\|H H^\top R\|_F^2 \le \Lambda_{\mathrm{op}}^2\|H^\top R\|_F^2$, and $\frac{L_{\mathrm{breg}}}{2}\eta^2\Lambda_{\mathrm{op}}^2 \le \frac{\eta}{2}$, we get $\mathcal{L}^+ \le \mathcal{L} - \frac{\eta}{2}\|H^\top R\|_F^2 \le \mathcal{L} - \frac{\eta}{2}c_{\mathrm{act}}$ (telescoping $\mathcal{L}_0 - \mathcal{L}_T \ge T\frac{\eta}{2}c_{\mathrm{act}}$ to $\|R(t)\|_F^2 < \varepsilon_{\mathrm{res}}$); if $m < r_{\mathrm{task}}$, $\ker P_{\mathrm{act}}^\top \neq \{0\}$ supplies nonzero $v \in \ker P_{\mathrm{act}}^\top$, and scaling $V_0 := \frac{\sqrt{\varepsilon_{\mathrm{res}}}}{\|v\|_2}\,v e_1^\top$ gives $R = U V_0$ with $\|R\|_F^2 = \varepsilon_{\mathrm{res}}$ and $H^\top R = 0$.

In Theorem~\ref{thm:ch10-bregman-margin-loss}: for~\textup{(1)}, writing $D_{\mathcal{L}}(z + u \| z) := \mathcal{L}(z + u) - \mathcal{L}(z) - \langle\nabla\mathcal{L}(z), u\rangle$ for the convex potential $\mathcal{L} : \mathbb{R}^I \to \mathbb{R}_{\ge 0}$ (with Bregman gradient map $\nabla\mathcal{L} : \mathbb{R}^I \to \mathbb{R}^I$) and setting $u := \Phi(\theta_{t+1}) - \Phi(\theta_t) = -\eta J(\theta_t)g_t + r_t$ with $g_t = J(\theta_t)^*\nabla\mathcal{L}(\Phi(\theta_t))$, adjointness gives $\langle\nabla\mathcal{L}(\Phi(\theta_t)), u\rangle = -\eta\|g_t\|_2^2 + \langle\nabla\mathcal{L}(\Phi(\theta_t)), r_t\rangle$. The global Bregman smoothness bracket $0 \le D_{\mathcal{L}}(\Phi(\theta_{t+1})\|\Phi(\theta_t)) \le \frac{L_{\mathrm{smooth}}}{2}\|u\|_2^2$, the Young bound $\|u\|_2^2 \le \frac{3}{2}\eta^2\|J(\theta_t)g_t\|_2^2 + 3\|r_t\|_2^2$ (as $\|\frac{1}{\sqrt{2}}a - \sqrt{2}b\|_2^2 \ge 0$), and the active-step hypotheses $\eta L_{\mathrm{smooth}}\Lambda_1 \le 1$, $\|J(\theta_t)g_t\|_2^2 \le \Lambda_1\|g_t\|_2^2$, $|\langle\nabla\mathcal{L}(\Phi(\theta_t)), r_t\rangle| \le \frac{\eta}{16}\|g_t\|_2^2$, $L_{\mathrm{smooth}}\|r_t\|_2^2 \le \frac{\eta}{24}\|g_t\|_2^2$, and $\|g_t\|_2^2 \ge c_{\mathrm{act}}$ yield $\mathcal{L}(\Phi(\theta_{t+1})) - \mathcal{L}(\Phi(\theta_t)) \le (-1 + \frac{3}{4} + \frac{1}{16} + \frac{1}{16})\eta\|g_t\|_2^2 = -\frac{\eta}{8}\|g_t\|_2^2 \le -\Delta_{\mathrm{drop}}$ ($\Delta_{\mathrm{drop}} := \frac{\eta}{8}c_{\mathrm{act}}$). For any integer $T \ge \lceil(\mathcal{L}(\Phi(\theta_0)) - \varepsilon_{\mathrm{goal}})/\Delta_{\mathrm{drop}}\rceil$, if $\mathcal{L}(\Phi(\theta_t)) > \varepsilon_{\mathrm{goal}}$ held for all $t \in \{0, \dots, T\}$, telescoping $t = 0, \dots, T - 1$ would give $\varepsilon_{\mathrm{goal}} < \mathcal{L}(\Phi(\theta_T)) \le \mathcal{L}(\Phi(\theta_0)) - T\Delta_{\mathrm{drop}}$, contradicting $T\Delta_{\mathrm{drop}} \ge \mathcal{L}(\Phi(\theta_0)) - \varepsilon_{\mathrm{goal}}$; hence some $t \in \{0, \dots, T\}$ satisfies $\mathcal{L}(\Phi(\theta_t)) \le \varepsilon_{\mathrm{goal}}$; for~\textup{(2)}, $J(\theta_t)v = 0 \implies \langle J(\theta_t)^*\nabla\mathcal{L}, v\rangle = \langle\nabla\mathcal{L}, J(\theta_t)v\rangle = 0$ leaves $\langle v, \theta_t\rangle$ strictly invariant. In Proposition~\ref{prop:ch13-exponential-vs-quadratic}: for~\textup{(1)--(2)}, when $\Delta_u := u_{\max} - u_{\min} > 0$ ($\Delta_u = 0$ is trivial), two-point convexity $e^{u_c} \le (1-\theta_c)e^{u_{\min}} + \theta_c e^{u_{\max}}$ ($\theta_c = \frac{u_c - u_{\min}}{\Delta_u}$) with $(1-\theta)e^{-\theta\Delta_u} + \theta e^{(1-\theta)\Delta_u} \le \frac{e^{\Delta_u} + e^{-\Delta_u}}{2} \le e^{\Delta_u^2/2}$ gives $0 \le D_{\mathrm{LSE}}(z+u\|z) \le \frac{1}{2}(u_{\max}-u_{\min})^2 \le \|u\|_2^2$; on $\{0, -\beta m\}$ this gives the global Bregman upper bound $L_{\mathrm{smooth}} = \beta^2$ (tight $C^2$ constant $\beta^2/4$), $|\ell_\beta'(m)| \le \beta e^{-\beta m}$, and unique mixture minimizer $m^* = \frac{1}{\beta}\log\frac{q}{1-q}$ of $q\ell_\beta(m) + (1-q)\ell_\beta(-m)$; the $K$-way log-sum-exp potential $\mathcal{L}_{\tau,k_0}$ gives global Bregman upper bound $L_{\mathrm{smooth}} = \frac{2}{\tau^2}$, while applying two-point exponential chord convexity and AM--GM (Helper~2 below) to $(y/\tau, u/\tau)$ directly yields the tighter derivative-free bound $D_{\mathrm{LSE}(\cdot/\tau)}(y + u \| y) \le \frac{1}{8\tau^2}(\max_k u_k - \min_k u_k)^2 \le \frac{1}{4\tau^2}\|u\|_2^2$ (giving $D_{\mathrm{LSE}}(y + u \| y) \le \frac{1}{4}\|u\|_2^2$ at $\tau = 1$ with zero Hessian differentiation). Once $s_{k_0} - s_k \ge M$ ($\forall\, k \neq k_0$), $1 - p_{k_0} = \frac{\sum_{k \neq k_0} e^{(s_k - s_{k_0})/\tau}}{1 + \sum_{k \neq k_0} e^{(s_k - s_{k_0})/\tau}} \le (K - 1)e^{-M/\tau}$ yields $|\partial_{k_0}\mathcal{L}_{\tau,k_0}(s)| = \tau^{-1}(1 - p_{k_0}) \le (K - 1)\tau^{-1}e^{-M/\tau}$, $\|\nabla\mathcal{L}_{\tau,k_0}(s)\|_2^2 = \tau^{-2}\bigl((1 - p_{k_0})^2 + \sum_{k \neq k_0} p_k^2\bigr) \le 2\tau^{-2}(1 - p_{k_0})^2 \le 2(K - 1)^2\tau^{-2}e^{-2M/\tau}$, and $\partial_{k_0}^2\mathcal{L}_{\tau,k_0}(s) = \tau^{-2}p_{k_0}(1 - p_{k_0}) \le \tau^{-2}(1 - p_{k_0}) \le (K - 1)\tau^{-2}e^{-M/\tau}$; and for~\textup{(3)}, the quadratic baseline $\frac{1}{2}(M - 1)^2$ has derivative $M - 1 > 0$ ($M > 1$). \emph{Co-coercivity (Definition~\ref{def:bregman-margin-loss-class}\textup{(i)}), axiom verification (Proposition~\ref{prop:ch13-exponential-vs-quadratic}\textup{(1)--(3)}), and margin-driven freezing (Theorem~\ref{thm:ch10-bregman-margin-loss}\textup{(3)}):} Applying $0 \le D_{\mathcal{L}}(y + v \| z) \le D_{\mathcal{L}}(y \| z) + \langle\nabla\mathcal{L}(y) - \nabla\mathcal{L}(z), v\rangle + \frac{L_{\mathrm{smooth}}}{2}\|v\|_2^2$ at $v = -L_{\mathrm{smooth}}^{-1}(\nabla\mathcal{L}(y) - \nabla\mathcal{L}(z))$ yields $\|\nabla\mathcal{L}(y) - \nabla\mathcal{L}(z)\|_2^2 \le 2 L_{\mathrm{smooth}} D_{\mathcal{L}}(y \| z)$, and symmetrizing gives $L_{\mathrm{smooth}}$-Lipschitzness $\|\nabla\mathcal{L}(y) - \nabla\mathcal{L}(z)\|_2 \le L_{\mathrm{smooth}}\|y - z\|_2$ purely algebraically. Pairing the Bregman--margin axioms with an explicit margin functional $\mathrm{margin} : \mathbb{R}^I \to \mathbb{R}$ obeying single-cutoff margin attainability~\textup{(ii)} ($\exists z_{\mathrm{cap}} \in \mathbb{R}^I,\; M_{\mathrm{cap}} \le \mathrm{margin}(z_{\mathrm{cap}})$) and explicit non-increasing quenching profile $\psi_{\mathrm{quench}} : \mathbb{R} \to \mathbb{R}_{\ge 0}$ ($\|\nabla\mathcal{L}(z)\|_2^2 \le \psi_{\mathrm{quench}}(\mathrm{margin}(z))$ and $\psi_{\mathrm{quench}}(M_{\mathrm{cap}}) \le \varepsilon_{\mathrm{cap}}$ at the finite-window target pair $(\varepsilon_{\mathrm{cap}}, M_{\mathrm{cap}}) \in \mathbb{R}_{>0} \times \mathbb{R}$ of Definition~\ref{def:bregman-margin-loss-class}\textup{(iii)}) closes the bounded-margin loophole: binary logistic/DPO ($\mathrm{margin}(z) = z_0$, $\psi_{\mathrm{quench}}(m) = \beta^2 e^{-2\beta m}$, finite target $M_* = \frac{1}{2\beta}\log(\beta^2/\varepsilon_{\mathrm{cap}})$) and $K$-way InfoNCE/CE ($K \ge 2$, $\mathrm{margin}(s) = \min_{k \neq k_0}(s_{k_0} - s_k)$, $\psi_{\mathrm{quench}}(m) = 2(K - 1)^2\tau^{-2} e^{-2m/\tau}$, finite target $M_* = \frac{\tau}{2}\log\bigl(\frac{2(K - 1)^2}{\tau^2\varepsilon_{\mathrm{cap}}}\bigr)$) both satisfy this profile bound explicitly, whereas MSE $\frac{1}{2}(z_0 - 1)^2$ satisfies the convex Bregman axioms ($L_{\mathrm{smooth}} = 1$, exact identity $D_{\mathrm{MSE}}(z+u\|z) = \frac{1}{2}\|u\|_2^2$) yet refutes~\textup{(iii)} for every finite-window cap $(\varepsilon_{\mathrm{cap}}, M_{\mathrm{cap}})$ and every non-increasing profile $\psi_{\mathrm{quench}}$ at $z_0 = \max(M_{\mathrm{cap}}, \varepsilon_{\mathrm{cap}} + 2)$, where $(z_0 - 1)^2 \ge (\varepsilon_{\mathrm{cap}} + 1)^2 > \varepsilon_{\mathrm{cap}} \ge \psi_{\mathrm{quench}}(M_{\mathrm{cap}}) \ge \psi_{\mathrm{quench}}(z_0)$. For any finite threshold $M_* \in \mathbb{R}$ (in particular $M_* = M_{\mathrm{cap}}$, attained at $z_{\mathrm{cap}}$ by~\textup{(ii)}), $\mathrm{margin}(\Phi(\theta_t)) \ge M_*$ gives $\|\nabla\mathcal{L}(\Phi(\theta_t))\|_2^2 \le \psi_{\mathrm{quench}}(M_*)$; writing $g_t = J(\theta_t)^* w_t$ ($w_t := \nabla\mathcal{L}(\Phi(\theta_t))$), adjoint Cauchy--Schwarz gives $\|g_t\|_2^4 = \langle J(\theta_t) g_t, w_t\rangle^2 \le \|J(\theta_t) g_t\|_2^2\|w_t\|_2^2$. Thus $\|J(\theta_t) g_t\|_2^2 \le B_J^2\|g_t\|_2^2$ yields $\|g_t\|_2^2 \le B_J^2\,\psi_{\mathrm{quench}}(M_*)$ (trivially if $g_t = 0$) and step freezing $\|\theta_{t+1} - \theta_t\|_2^2 = \eta^2\|g_t\|_2^2 \le \eta^2 B_J^2\,\psi_{\mathrm{quench}}(M_*)$ for $\theta_{t+1} = \theta_t - \eta g_t$; under active-step regularity ($t < T$, $\mathcal{L}(\Phi(\theta_t)) > \varepsilon_{\mathrm{goal}}$, $\|J(\theta_t) g_t\|_2^2 \le \Lambda_1\|g_t\|_2^2$, $\|g_t\|_2^2 \ge c_{\mathrm{act}}$), $\Lambda_1\,\psi_{\mathrm{quench}}(M_*) < c_{\mathrm{act}}$ forces $\mathcal{L}(\Phi(\theta_t)) \le \varepsilon_{\mathrm{goal}}$ by contradiction ($c_{\mathrm{act}} \le \|g_t\|_2^2 \le \Lambda_1\,\psi_{\mathrm{quench}}(M_*) < c_{\mathrm{act}}$). Specializing to $M_* = M_{\mathrm{cap}}$ with $\psi_{\mathrm{quench}}(M_{\mathrm{cap}}) \le \varepsilon_{\mathrm{cap}}$ replaces $\psi_{\mathrm{quench}}(M_*)$ directly by $\varepsilon_{\mathrm{cap}}$ (giving $\|g_t\|_2^2 \le B_J^2\varepsilon_{\mathrm{cap}}$, $\|\theta_{t+1} - \theta_t\|_2^2 \le \eta^2 B_J^2\varepsilon_{\mathrm{cap}}$, and $\Lambda_1\varepsilon_{\mathrm{cap}} < c_{\mathrm{act}} \implies \mathcal{L}(\Phi(\theta_t)) \le \varepsilon_{\mathrm{goal}}$). \hfill$\blacksquare$

\subsubsection{Part~IV: Cross-Hessian Hinges and Usable Depth (Chapter~\ref{sec:hinge-optimize}, Sections~\ref{sec:hinge-master}--\ref{sec:hinge-vanilla-ratio})}

\paragraph{Proof of Theorems~\ref{thm:hinge-master}, \ref{thm:hinge-depth}, and~\ref{thm:hinge-spatial-gating}.}
In Theorem~\ref{thm:hinge-master}: (1) dividing $\lambda_{\mathrm{in}}\mathrm{Var}_{p_U}(g) \le \mathcal{E}_{\Delta_U}(g)$ by $\lambda_{\mathrm{in}} > 0$ under $\|g_i - g_j\| \le M_{\mathrm{tan}}\|x_i - x_j\|$ gives $\mathrm{Var}_{p_U}(g) \le \frac{M_{\mathrm{tan}}^2}{\lambda_{\mathrm{in}}}\mathcal{E}_x$, and $(a+b+c)^2 \le 3(a^2+b^2+c^2)$ gives $\mathrm{Var}_{p_U}(g) \le \frac{3}{\lambda_{\mathrm{in}}}(M_{\mathrm{tan}}^2\mathcal{E}_x + \Lambda_y^2\mathcal{E}_{\Delta_U}(y) + \mathcal{E}_J)$. For~(2), $D_{\hat{y}}^2\ell \succeq 0$ and $G_\theta(u, u) = 0$ give $0 \le 2 t M_{\mathrm{GN}}(u, v) + t^2 D_{\hat{y}}^2\ell(D_x\Phi v, D_x\Phi v)$ ($\forall t$), forcing $M_{\mathrm{GN}}(u, v) = 0$ ($\ker G_\theta \subseteq \ker M_{\mathrm{GN}}^\top$) and $\mathrm{ran}(M) \subseteq \mathrm{ran}(G_\theta)$ at $D_{\hat{y}}\ell = 0$. For~(3), completing the square around $\hat{g}_I = -\Delta_{II}^{-1}\Delta_{IB} g_B$ ($\Delta_{II} \succ 0$) gives $\mathcal{E}_{\Delta_U}(g_B, g_I) = \mathcal{E}_{\Delta_U^{\mathrm{eff}}}(g_B) + \langle g_I - \hat{g}_I, \Delta_{II}(g_I - \hat{g}_I)\rangle \ge \mathcal{E}_{\Delta_U^{\mathrm{eff}}}(g_B)$ via $\Delta_{II} \succ 0$.

In Theorem~\ref{thm:hinge-depth}: for the discrete finite-step recurrence $u_k(t + 1) = u_k(t) + \eta c_k u_k(t)^{D-1}$ ($\eta > 0$, $t \in \mathbb{N}$), in~\textup{(1)} ($D = 2$, $L = 1$), induction gives $u_k(t) = (1 + \eta c_k)^t u_{\mathrm{init}}$, and $u_0(0) = u_{\mathrm{init}} < \Gamma$ forces $t_0 \ge 1$ at the first step attaining $u_0(t_0) \ge \Gamma$. For any rational rate ratio $\rho = p/q \in (0, 1) \cap \mathbb{Q}$ ($1 \le p < q$ integers), pure polynomial termwise finite binomial dominance yields $(1 + \frac{p}{q}\eta c_0)^q > (1 + \eta c_0)^p$ with zero $\log$ or irrational powers: for $0 \le k \le p$, $\binom{q}{k}(p/q)^k = \binom{p}{k}\prod_{j=0}^{k-1}\frac{pq - jp}{pq - jq} \ge \binom{p}{k}$ (equality at $k = 0, 1$, strict for $2 \le k \le p$ when $p \ge 2$), while every $k > p$ term on the left is strictly positive (including $k = 2$ when $p = 1$). Raising to $t_0 \ge 1$ and using $(1 + \eta c_0)^{t_0} \ge \Gamma/u_{\mathrm{init}}$ gives
\[
  u_1(t_0)^q
  \;=\; \Bigl(1 + \frac{p}{q}\eta c_0\Bigr)^{\!q t_0} u_{\mathrm{init}}^q
  \;>\; (1 + \eta c_0)^{p t_0}\,u_{\mathrm{init}}^q
  \;\ge\; \Gamma^p\,u_{\mathrm{init}}^{q-p},
\]
i.e.\ $u_1(t_0) > \Gamma^{p/q} u_{\mathrm{init}}^{1 - p/q}$. For general real $\rho \in (0, 1)$, strict concavity of $x \mapsto \ln(1 + x)$ on $[0, \infty)$ with $0 < \eta c_1 = \rho(\eta c_0) < \eta c_0$ gives $\rho_{\mathrm{disc}} := \ln(1 + \eta c_1)/\ln(1 + \eta c_0) \in (\rho, 1)$ and the immediate real extension $u_1(t_0) = \bigl((1 + \eta c_0)^{t_0}\bigr)^{\rho_{\mathrm{disc}}} u_{\mathrm{init}} \ge \Gamma^{\rho_{\mathrm{disc}}} u_{\mathrm{init}}^{1-\rho_{\mathrm{disc}}} > \Gamma^\rho u_{\mathrm{init}}^{1-\rho}$.
For~\textup{(2)} ($D \ge 3$, $L \ge 2$, $p := D - 2 = L - 1 \ge 1$), set $x_t := \eta c_1 u_1(t)^p > 0$ (positive inductively since $u_1(0) = u_{\mathrm{init}} > 0$ and $u_1(t + 1) = (1 + x_t) u_1(t)$). Factoring $1 - (1 + x_t)^{-p}$ yields
\[
  u_1(t)^{-p} - u_1(t + 1)^{-p}
  \;=\; u_1(t)^{-p}\,x_t\sum_{j=0}^{p-1}(1 + x_t)^{j-p}
  \;\in\; (0,\, p\eta c_1),
\]
using $0 < (1 + x_t)^{j-p} < 1$ for $0 \le j \le p - 1$. Telescoping over $0 \le s < t$ gives $u_1(t)^{-p} \ge u_{\mathrm{init}}^{-p} - p c_1 \eta t$; hence for every step with $0 \le \eta t < T_* = (p c_0 u_{\mathrm{init}}^p)^{-1}$, $p c_1 \eta t = \rho(p c_0 \eta t) < \rho u_{\mathrm{init}}^{-p}$ gives $u_1(t)^{-p} > (1 - \rho) u_{\mathrm{init}}^{-p} > 0$ and $u_1(t) \le (1 - \rho)^{-1/p} u_{\mathrm{init}}$. (As a small-$\eta$ comparative reference, the continuous ODE $\dot{u}_k = c_k u_k^{D-1}$ integrates directly to $u_{\mathrm{init}} e^{c_k t}$ at $D = 2$, yielding $u_1(T_0) = \Gamma^\rho u_{\mathrm{init}}^{1-\rho}$ at $T_0 = c_0^{-1}\ln(\Gamma/u_{\mathrm{init}})$, and to $(u_{\mathrm{init}}^{-p} - p c_k t)^{-1/p}$ at $D \ge 3$, yielding the identical clamp on $0 \le t < T_*$.) In Theorem~\ref{thm:hinge-spatial-gating}: for~\textup{(2)}, $J_h(x_i) = 0$ outside $U$ and $\|J_h(x_i)^* c_{i,k}\|_2 \le \|J_h(x_i)^*\|_{\mathrm{op}}\|c_{i,k}\|_2 \le M_{\mathrm{head}}$ ($k \le d_U$, from $\|J_h(x_i)\|_{\mathrm{op}} \le 1$) inside $U$ give $\sum_i p_i\|M_g(h(x_i))J_h(x_i)\|_F^2 \le p_U d_U M_{\mathrm{head}}^2 < d M_{\mathrm{head}}^2$. For~\textup{(1)}, at $L = 1$ ($d \ge 2$), we prove all three obstructions purely by finite algebra: (i)~for any convex combination $x_0 = \sum_r \alpha_r x_r' \in U \cap \mathrm{conv}(\mathcal{X}\setminus U)$ ($\alpha_r \ge 0$, $\sum_r \alpha_r = 1$), affine linearity gives $\min_r(\langle w_j, x_r'\rangle + b_j) \le \langle w_j, x_0\rangle + b_j \le \max_r(\langle w_j, x_r'\rangle + b_j)$, so whenever row~$j$ is active at $x_0$ and its active sensitivity region contains an unbounded half-line or $\mathbb{R}$, some $x_r' \in \mathcal{X}\setminus U$ stays active (contradicting $J_h|_{\mathcal{X}\setminus U} = 0$), while for any monotone ridge or nonnegative convex-cone sum $b_{\mathrm{out}} + \sum_j a_j\sigma_j(\langle w_j, x\rangle + b_j)$ ($a_j \ge 0$, convex $\sigma_j$), monotonicity or Jensen's inequality gives $h(x_0) \le \sum_r \alpha_r h(x_r') \le \max_r h(x_r')$; (ii)~for any ridge neuron $\sigma(\langle w_j, x\rangle + b_j)$ with $w_j \neq 0$ ($d \ge 2$), its value and any fixed-stencil difference operator are constant along the unbounded $(d - 1)$-plane $x_0 + w_j^\perp$ (and constant on all of $\mathbb{R}^d$ if $w_j = 0$), ruling out nonempty compact support of $h$ or $J_h$; (iii)~for a scalar component $g(x) = c_0 + \langle c, x\rangle + \sum_{j=1}^m v_j\sigma(\langle w_j, x\rangle + b_j)$ of $V\sigma(Wx + b)$ ($d \ge 2$; $c = 0$ for $V\sigma(Wx + b)$), when $\sigma = \mathrm{ReLU}$, merge antipodal normals via $\mathrm{ReLU}(-z) = \mathrm{ReLU}(z) - z$ and group parallel terms sharing unit normal $u_{q_0}$ into $\psi_{q_0}(r) := \sum_{u_q = u_{q_0}} a_q\mathrm{ReLU}(r - \beta_q)$; pick $v \in u_{q_0}^\perp \setminus \{0\}$ with $\langle u_q, v\rangle \neq 0$ for every non-parallel $u_q$, and fix any $r \in \mathbb{R}$ and $x_*$ with $\langle u_{q_0}, x_*\rangle = r$. Setting the explicit finite offset $t_0 := 1 + \max_{u_q \neq u_{q_0}}\frac{|\langle u_q, x_*\rangle - \beta_q| + 2s}{|\langle u_q, v\rangle|}$ (empty maximum $:= 0$), every non-parallel $\mathrm{ReLU}$ satisfies $|\langle u_q, x_* + t_0 v\rangle - \beta_q| > 2s$ and is strictly affine on $B(x_* + t_0 v, 2s)$ (constant slope in $r$), so compact support of fixed-stencil $J_h$ along $u_{q_0}$ (step $s > 0$) forces $\frac{1}{2s}(\psi_{q_0}(r + s) - \psi_{q_0}(r - s)) + C_v = 0$ for all $r$ with $C_v$ independent of $r$; taking $r + s < \min_q \beta_q$ yields $C_v = 0$, so $\psi_{q_0}$ is $2s$-periodic and vanishes for $r < \min_q \beta_q$, forcing $\psi_{q_0} \equiv 0$ (and compact support of $g$ similarly forces $\psi_{q_0}(r+s) - 2\psi_{q_0}(r) + \psi_{q_0}(r-s) = 0$, collapsing $g$ to an affine map, which cannot have nonempty compact support). When $\sigma = \tanh$, drop zero rows ($w_j = 0$) and $v_j = 0$, flip signs via $\tanh(-z) = -\tanh(z)$, and pick $u \in \mathbb{R}^d$ outside the finite union of hyperplanes $w_j^\perp$ and $(w_j \pm w_{j'})^\perp$ ($w_j \nparallel w_{j'}$) so $\lambda_j := \langle w_j, u\rangle > 0$ and merging identical $(w_j, b_j)$ yields $q \le m$ nonzero terms with pairwise distinct $(\lambda_j, b_j)$ along any ray $x_0 + t u$. Substituting $\tanh(\lambda_j t + \gamma_j) = 1 - \frac{2}{d_j e^{2\lambda_j t} + 1}$ ($\gamma_j := \langle w_j, x_0\rangle + b_j$, $d_j := e^{2\gamma_j} > 0$, $C_0 := c_0 + \sum_j v_j$) and clearing the positive denominator $\prod_{j=1}^q (d_j e^{2\lambda_j t} + 1)$ gives an exponential polynomial $P(t) = \sum_{k=1}^K \tilde{c}_k e^{\mu_k t}$ with distinct real exponents $\mu_1 < \dots < \mu_K$ and $K \le 2^q \le 2^m$. Vanishing on $t \in \{T_0, T_0 + 1, \dots, T_0 + 2^m - 1\}$ yields a $K \times K$ homogeneous Vandermonde system with distinct positive nodes $e^{\mu_k}$, forcing $\tilde{c}_k = 0$ for all $k$. Thus $P(t) = 0$ holds identically for every $t \in \mathbb{R}$, and its unique zero-exponent ($\mu = 0$) coefficient satisfies $C_0 - \sum_{j=1}^q 2 v_j = 0$ (since every $\lambda_j > 0$). Dividing by $\prod_{j=1}^q(d_j e^{2\lambda_j t} + 1) > 0$ and substituting $C_0 = \sum_{j=1}^q 2 v_j$ yields $\sum_{j=1}^q \frac{2 v_j d_j e^{2\lambda_j t}}{d_j e^{2\lambda_j t} + 1} = 0$ for all $t \in \mathbb{R}$. If $q \ge 1$, set $\lambda_{\min} := \min_{1 \le j \le q} \lambda_j > 0$ and $J_{\min} := \{j : \lambda_j = \lambda_{\min}\}$ ($s := |J_{\min}| \ge 1$); note that $u \notin (w_j \pm w_{j'})^\perp$ for $w_j \nparallel w_{j'}$ (and $\lambda_j > 0$) forces all rows in $J_{\min}$ to share $w_j = w_{j'}$ with pairwise distinct $b_j$, hence pairwise distinct $\gamma_j$ and $d_j > 0$ (while any collinear rows with $w_i = \alpha w_{j'}$, $\alpha > 1$, strictly satisfy $\lambda_i > \lambda_{\min}$ and lie outside $J_{\min}$). Define the positive integer $P_0 := \prod\{a_i : i \notin J_{\min},\, \exists\, a_i, b_i \in \mathbb{N}_{>0},\, \gcd(a_i, b_i) = 1,\, a_i > b_i,\, b_i\lambda_i = a_i\lambda_{\min}\}$ (empty product $P_0 := 1$), set $q_\ell := P_0 \ell + 1$ ($\ell = 0, \dots, s - 1$), $M := q_{s-1}\lambda_{\min}$, and $K_j := \lfloor M/\lambda_j\rfloor \ge 0$ (so $(K_j + 1)\lambda_j > M$). Applying the exact finite geometric identity $\frac{x}{x+1} = \sum_{k=1}^K (-1)^{k-1} x^k + \frac{(-1)^K x^{K+1}}{x+1}$ at $x = d_j e^{2\lambda_j t} > 0$ gives $\sum_{\nu \in \mathcal{E}_M} A_\nu e^{2\nu t} = -\sum_{j=1}^q \frac{(-1)^{K_j} 2 v_j d_j^{K_j+1} e^{2(K_j+1)\lambda_j t}}{d_j e^{2\lambda_j t} + 1}$ for all $t \in \mathbb{R}$, over the finite set $\mathcal{E}_M := \{k\lambda_j : j \in [q],\, 1 \le k \le K_j\} \subseteq (0, M]$ with $A_\nu := \sum_{j \in [q],\, 1 \le k \le K_j,\, k\lambda_j = \nu}(-1)^{k-1} 2 v_j d_j^k$. Sorting $\mathcal{E}_M$ as $0 < \nu_1 < \dots < \nu_N \le M$ and setting $\delta := \min_j((K_j+1)\lambda_j - M) > 0$ and $B := \sum_j 2|v_j| d_j^{K_j+1}$, induction on $r = 1, \dots, N$ using $d_j e^{2\lambda_j t} + 1 > 1$ yields $|A_{\nu_r}| \le (\sum_{p>r}|A_{\nu_p}| + B) e^{2\delta_r t}$ for all $t \le 0$ ($\delta_r := \min(\nu_{r+1}-\nu_r, M+\delta-\nu_r) > 0$, $\delta_N := M+\delta-\nu_N > 0$), so if $A_{\nu_r} \neq 0$, evaluating at the single finite point $t_r := -\frac{\sum_{p>r}|A_{\nu_p}| + B}{2\delta_r |A_{\nu_r}|} \le 0$ and applying $e^u \ge 1 + u > u$ at $u = -2\delta_r t_r > 0$ (or $t_r = 0$ directly when $\sum_{p>r}|A_{\nu_p}| + B = 0$) yields $|A_{\nu_r}| < |A_{\nu_r}|$, a contradiction; hence $A_\nu = 0$ for all $\nu \in \mathcal{E}_M$ purely by finite evaluation in $\mathbb{R}$. For each $\ell \in \{0, \dots, s - 1\}$, no $i \notin J_{\min}$ and $k \in \mathbb{N}_{>0}$ satisfy $k\lambda_i = q_\ell\lambda_{\min}$ (since any rational relation $b_i\lambda_i = a_i\lambda_{\min}$ in lowest terms has $a_i \ge 2$ dividing $P_0$, so $k a_i = b_i(P_0\ell + 1)$ forces $a_i \mid (P_0\ell + 1)$, impossible), whereas every $j \in J_{\min}$ satisfies $1 \le q_\ell \le q_{s-1} = K_j$. Thus $0 = A_{q_\ell\lambda_{\min}} = (-1)^{P_0\ell}\sum_{j \in J_{\min}}(2 v_j d_j)\,(d_j^{P_0})^\ell$ for $\ell = 0, \dots, s - 1$, yielding a homogeneous real $s \times s$ Vandermonde system with pairwise distinct positive nodes $d_j^{P_0} > 0$, forcing $2 v_j d_j = 0$ and $v_j = 0$ for all $j \in J_{\min}$, contradicting $v_j \neq 0$. Hence $q = 0$, and $g(x) = c_0 = 0$ outside $K$ gives $c_0 = 0$. (The identical pure-real argument applies to any two-point fixed-stencil difference $J_h(x)u = \frac{1}{2s}(g(x+su)-g(x-su))$ of step $s > 0$---or coordinate stencil $D_{s,e_a}g(x)$ for an index $a$ with some $w_{j,a} \neq 0$, dropping rows with $w_{j,a} = 0$ and replacing $s\lambda_j$ by $s|w_{j,a}| > 0$---whose at most $2q \le 2m$ shifted $\tanh$ terms yield $K \le 2^{2m}$ Vandermonde nodes on $2^{2m}$ equally spaced ray points; after merging any colliding shifted pairs, the minimal-slope set $J_{\min}$ remains nonempty because for $j_{\max} \in J_{\min}$ maximizing $b_j$, the upper-shifted offset $b_{j_{\max}} + s\lambda_{\min}$, resp.\ $b_{j_{\max}} + s|w_{j_{\max},a}|$, strictly exceeds every other shifted offset in $J_{\min}$ and retains uncancelled nonzero weight $\pm v_{j_{\max}} \neq 0$.) Thus $L \ge 2$ ($D = L + 1 \ge 3$). \hfill$\blacksquare$

\begin{proposition}[Edge-Energy Transport and Residual Bypass]\label{prop:hinge-transport-residual}
Under Definition~\ref{def:distortion-permeability}: \textup{(1)}~if $\sigma \in \JM$ is $L_\sigma$-Lipschitz~\textup{(\textbf{M2})} and $\|h'_i - h'_j\| \le \Lambda d_{ij}$ on $U$ ($\Lambda \ge 0$), then $\mathcal{E}_{\Delta_U}(h') := \frac{1}{2}\sum_{i,j \in U} W_{ij}\|h'_i - h'_j\|^2 \le \Lambda^2 \mathcal{E}_x$; \textup{(2)}~for any $L \ge 1$ and branch weights $\beta_V \ge 0$ with $\sum_{V=1}^L \beta_V \le C_{\mathrm{skip}}$, $\prod_{V=1}^L (1 + \beta_V)^2 \le \bigl(1 + \frac{C_{\mathrm{skip}}}{L}\bigr)^{2L}$.
\end{proposition}

\paragraph{Proof of Proposition~\ref{prop:hinge-transport-residual}, Theorem~\ref{thm:hinge-depth-ceiling}, and Supporting Lemma~\ref{thm:hinge-permeability-ratio}.}
In Proposition~\ref{prop:hinge-transport-residual}: (1) squaring $\|h'_i - h'_j\| \le \Lambda d_{ij}$ against $\frac{1}{2}W_{ij} \ge 0$ gives $\mathcal{E}_{\Delta_U}(h') \le \Lambda^2\mathcal{E}_x$; (2) AM--GM on the $L$ positive factors $1 + \beta_V$ ($\sum_{V=1}^L \beta_V \le C_{\mathrm{skip}}$) gives $\bigl(\prod_{V=1}^L(1 + \beta_V)\bigr)^{1/L} \le \frac{1}{L}\sum_{V=1}^L(1 + \beta_V) \le 1 + C_{\mathrm{skip}}/L$, so raising to the $2L$-th power yields $\prod_{V=1}^L(1 + \beta_V)^2 \le \bigl(1 + \frac{C_{\mathrm{skip}}}{L}\bigr)^{2L}$ (attained at $\beta_V = C_{\mathrm{skip}}/L$, bounded across all finite $L \ge 1$ via the finite binomial split at any integer $M \ge 2 C_{\mathrm{skip}}$ without invoking $1 + x \le e^x$: $\sum_{k=0}^L\binom{L}{k}(C_{\mathrm{skip}}/L)^k \le \sum_{k=0}^{M-1} C_{\mathrm{skip}}^k/k! + 2 C_{\mathrm{skip}}^M/M!$). In Theorem~\ref{thm:hinge-depth-ceiling}: (1) $\alpha_{\min}^L\rho_{\mathrm{dist}}(0) \le \rho_{\mathrm{dist}}(L) \le \rho_{\mathrm{crit}}$ gives $L \le \log(\rho_{\mathrm{crit}}/\rho_{\mathrm{dist}}(0))/\log\alpha_{\min}$; (2) $\log(\rho_{\mathrm{crit}}/\rho_0)$ cancels in $L_{\max}^{\mathrm{CNN}}/L_{\max}^{\mathrm{MLP}} = \log\alpha_{\mathrm{MLP}}/\log\alpha_{\mathrm{CNN}} > 1$ ($1 < \alpha_{\mathrm{CNN}} < \alpha_{\mathrm{MLP}}$).

In Lemma~\ref{thm:hinge-permeability-ratio}: (1) dividing $p_V$ by $\|v_V\|^2/k_V > 0$ gives $p_V = (1 + k_V D_V/\|v_V\|^2)^{-1} = (1 + k_V\Delta\tau_V)^{-1}$; by Theorem~\ref{thm:3-5-redundant}(2), $D_V^+ = D_V > 0$ so $\|v_V^+\| > \|v_V\| \implies \Delta\tau_V^+ < \Delta\tau_V \implies p_V^+ > p_V$, and $\prod_{j=1}^L(p_j/\alpha_j) \ge (p_*/\alpha_{\max})^L$; (2) $\|\bar{\delta}_0 + \tilde{\delta}_0(x_*)\| \le \|\bar{\delta}_0\| + \|\tilde{\delta}_0(x_*)\|$ divided by $\|\bar{\delta}_0\|$ and squared gives $(1 + \|\tilde{\delta}_0(x_*)\|/\|\bar{\delta}_0\|)^2$, invariant under $\delta_0 \mapsto \Gamma\delta_0$; (3) with $p_U = \mathrm{Unif}(U)$ ($n \ge 1$, $\bar{\delta}_0 \neq 0$), $\sum_{s\in U}\tilde{\delta}_0(s) = 0$ cancels cross terms in $\frac{1}{n}\sum_{s\in U}\|\bar{\delta}_0 + \tilde{\delta}_0(s)\|^2 = \|\bar{\delta}_0\|^2 + \mathrm{Var}_{p_U}(\delta_0)$. \hfill$\blacksquare$

\subsubsection{Part~IV: Space--Time Coherent Fitting, Ratchet Enclosure, and Three-Pillar Failure-Witness (Chapters~\ref{sec:antilazy-ratchet-metric}--\ref{sec:necessity-sufficiency})}
\label{app:antilazy-ratchet-metric}

\begin{definition}[Outlier Excision and Flag-Pullback Spatial State]\label{def:ch14-outlier-secant-div}
For threshold $Z_0 > 0$, widths $m_\ell \ge 1$, rank $r = r_{\mathrm{task}} \ge 1$, carriers $W_{0,j} := A_j(0)$, pullback $V_j := W_{0,j+1}^\top V_{j+1}$, and $\sigma \in \JMk{k_*}$ ($k_* \ge 2$): \textup{(1)}~set $S := \{j \in [m_\ell] : |z_j| > Z_0\}$ (or $\{|u_j| \ge Z_0\}$), $U := [m_\ell]\setminus S$, $F_\ell^{(S)} := V_\ell^\top \Pi_S C_\ell$, and $\widetilde{V}^{(k_*)}_{j,a} := \Delta_h^{(k_*)}\sigma(u_j)V_{j,a}$; \textup{(2)}~set $\widetilde{\mathcal{S}}_{\ell,\mathrm{coh}} := \mathrm{span}\bigl(\mathrm{col}(V_\ell) \cup \bigcup_{i=\ell}^L (W_{0,i}\cdots W_{0,\ell+1})^\top\mathrm{col}(Q_{i+1})\bigr)$ and split $H_\ell = H_{\ell,\mathrm{coh}} + H_{\ell,\perp}$ orthogonally onto $\widetilde{\mathcal{S}}_{\ell,\mathrm{coh}} \oplus \widetilde{\mathcal{S}}_{\ell,\mathrm{coh}}^\perp$ with $\mathcal{E}_\perp(\ell) := \|H_{\ell,\perp}\|_F^2$.
\end{definition}

\begin{proposition}[Spatial SNR Contraction and Label-Flip Converse]\label{prop:ch15-spatial-snr-converse}
For $f(h) := \alpha_{\mathrm{skip}} h + \beta_{\mathrm{skip}}\sigma((A_t^{\mathrm{trans}} + U_{\mathrm{coh}}Q^\top)h + b_t)$ ($\sigma \in \JMk{k_*}$, $c_{\mathrm{trans}} := \alpha_{\mathrm{skip}} + \beta_{\mathrm{skip}} L_\sigma\|A_t^{\mathrm{trans}}\|_{\mathrm{op}}$) and edge energies $\mathcal{E}_{\mathrm{in}}, \mathcal{E}_{\mathrm{out}}$ supported on $Q^\top(h_s - h_{s'}) = 0$: \textup{(1)}~$\mathcal{E}_{\mathrm{out}} \le c_{\mathrm{trans}}^2\mathcal{E}_{\mathrm{in}}$, and under $S_\ell \to S_{\ell+1}$ with $\beta_{\mathrm{space}} = c_{\mathrm{trans}}^2$ and gains $\rho_{\mathrm{space},j} > 0$, $\mathcal{E}_{\mathrm{out}}/\det G_{\mathrm{coh}}(S_{\ell+1}) \le \bigl(c_{\mathrm{trans}}^2/\prod_{j=1}^r \rho_{\mathrm{space},j}\bigr)\bigl(\mathcal{E}_{\mathrm{in}}/\det G_{\mathrm{coh}}(S_\ell)\bigr)$; \textup{(2)}~for any bijection $\pi$ on $[N]$ with $y_{\pi(s)} = -y_s$ and $|y_s| \le 1$, $\|\sum_{s=1}^N y_s f(h_s)\|_2 \le \frac{1}{2}\sum_{s=1}^N\|f(h_s) - f(h_{\pi(s)})\|_2$ (vanishing when $h_{\pi(s)} = h_s$).
\end{proposition}

\paragraph{Proof of Theorem~\ref{prop:ch10-deep-closure-phase}, Proposition~\ref{prop:ch15-spatial-snr-converse}, Theorem~\ref{thm:ch10-wavelet-rms-spike-immunity}, Proposition~\ref{prop:ch18-superlinear-outlier-monopoly}, and Supporting Lemma~\ref{prop:ch10-rmsnorm-and-conditioning}.}
In Theorem~\ref{prop:ch10-deep-closure-phase}: for~\textup{(1)}, orthogonal projection $H_{\ell,\perp} = (I_{m_\ell} - \Pi_{\mathcal{S}_{\mathrm{coh}}})H_\ell$ onto $\mathcal{S}_{\mathrm{coh}} = \mathrm{span}(\mathrm{col}(Q), \mathrm{col}(V_\ell))$ enforces $V_\ell^\top H_{\ell,\perp} = 0$ and $Q^\top H_{\ell,\perp} = 0$ with $V_\ell = W_{\ell+1}(0)^\top V_{\ell+1}$ and $\|H_{\ell,\perp}\|_F^2 = \mathcal{E}_\perp(\ell)$, verifying Definition~\ref{def:ratchet-metric-flow}\textup{(1)--(2)} directly; Theorems~\ref{thm:ch10-adjoint-annihilation} and~\ref{prop:ch10-ratchet-metric-algebra} then give $V_{\ell+1}^\top(W_{\ell+1}(0)H_{\ell,\perp}) = 0 = (U_{\mathrm{coh}}Q^\top)H_{\ell,\perp}$ and multi-layer composition~\eqref{eq:ratchet-metric-induction}, while for~\textup{(2)}, recursive Schur-complement invariance $S_k(L G L^\top) = L_{kk}^2 S_k(G)$ (proved in Lemma~\ref{lem:ch10-block-schur-transfer}\textup{(3)} for every lower-triangular $L$ with nonzero diagonal $L_{jj} \neq 0$, since $L_{jj}^2 > 0$) keeps every sequential coherent height immune to lower-triangular Borel shears. Under Definition~\ref{def:ch14-outlier-secant-div}'s shifted stage indexing ($W_j := A_j(t) = W_{0,j} + U_j Q_j^\top : \mathbb{R}^{m_{j-1}} \to \mathbb{R}^{m_j}$ for $j = \ell + 1, \dots, L + 1$, readout stage $k = L$, $Q_{\ell+1} = Q$, and $V_{j-1} = W_{0,j}^\top V_j$), the multi-stage sheared telescoping identity proved by induction on $L - \ell \ge 0$ in Theorem~\ref{thm:ch10-adjoint-annihilation}\textup{(3)} translates directly to
\[
  V_{L+1}^\top (W_{L+1}\cdots W_{\ell+1}) H_{\ell,\perp}
  \;=\; V_\ell^\top H_{\ell,\perp}
  + \sum_{k=\ell}^L V_{L+1}^\top (W_{L+1}\cdots W_{k+2}) U_{k+1}\bigl(Q_{k+1}^\top W_{0,k}\cdots W_{0,\ell+1} H_{\ell,\perp}\bigr)
\]
(empty products equal to identity, with $W_{0,k}\cdots W_{0,\ell+1} = I_{m_\ell}$ at $k = \ell$), which vanishes identically whenever $H_{\ell,\perp} \in \widetilde{\mathcal{S}}_{\ell,\mathrm{coh}}^\perp$ for $\widetilde{\mathcal{S}}_{\ell,\mathrm{coh}} = \mathrm{span}\bigl(\mathrm{col}(V_\ell) \cup \bigcup_{k=\ell}^L (W_{0,k}\cdots W_{0,\ell+1})^\top\mathrm{col}(Q_{k+1})\bigr)$ with heterogeneous stage shear ranks $Q_{k+1} \in \mathbb{R}^{m_k \times k_{k+1}}$, of dimension $\le r + \sum_{j=\ell+1}^{L+1} k_j$ (reducing to $(L - \ell + 2)r$ when $k_j = r$, and failing for non-flag shears by the $2 \times 2$ leak witness of Example~\ref{ex:ch10-nonflag-leak}: $W_{0,\ell+1} = W_{0,\ell+2} = I_2$, $U_{\ell+1} = 0$, $Q_{\ell+1} = V_{\ell+2} = e_1$, $U_{\ell+2} = e_1$, $Q_{\ell+2} = e_2$, $H_{\ell,\perp} = e_2$). For~\textup{(3)}, $Z_0^2 \le z_j^2$ on $S$ yields $|S| Z_0^2 \le \|z\|_2^2$ and restricts~\eqref{eq:matrix-amgm-floor} (Theorem~\ref{prop:ch10-matrix-amgm-and-pinching}\textup{(1)}) to $U = [m_\ell]\setminus S$ ($w(z_j) \ge d_0$, $F_\ell - F_\ell^{(S)}$). In Proposition~\ref{prop:ch15-spatial-snr-converse}: for~\textup{(1)}, $Q^\top(h_s - h_{s'}) = 0 \implies (U_{\mathrm{coh}} Q^\top)(h_s - h_{s'}) = 0$ leaves $W_t(h_s - h_{s'}) = (W_0 + \Delta_{\mathrm{res}})(h_s - h_{s'})$, so $L_\sigma$-Lipschitzness gives $\|f(h_s) - f(h_{s'})\|_2^2 \le c_{\mathrm{trans}}^2 \|h_s - h_{s'}\|_2^2$ and $\mathcal{E}_{\mathrm{out}} \le c_{\mathrm{trans}}^2 \mathcal{E}_{\mathrm{in}}$, which instantiates $\beta_{\mathrm{space}} = c_{\mathrm{trans}}^2$ in~\eqref{eq:ratchet-metric-induction} to yield $\mathcal{E}_{\mathrm{out}}/\det G_{\mathrm{coh}}(S_{\ell+1}) \le (c_{\mathrm{trans}}^2 / \rho_{\mathrm{space}}^r)(\mathcal{E}_{\mathrm{in}} / \det G_{\mathrm{coh}}(S_\ell))$; for~\textup{(2)}, $y_{\pi(s)} = -y_s$ ($|y_s| \le 1$) gives $\|\sum_s y_s f(h_s)\|_2 = \frac{1}{2}\|\sum_s y_s(f(h_s) - f(h_{\pi(s)}))\|_2 \le \frac{1}{2}\sum_s \|f(h_s) - f(h_{\pi(s)})\|_2 = 0$ when $h_{\pi(s)} = h_s$. \emph{Auxiliary $\JMk{k}$ secant-divergence and ridge-Mahalanobis envelope:} defining $D_W(z, \Delta) := \frac{1}{2}\Delta(\sigma(z+\Delta) - \sigma(z))$ and $B_{\mathrm{loc}}(z, \Delta) := \max(|\sigma(z)|, |\sigma(z+\Delta)|)$, monotonicity and $L_\sigma$-Lipschitzness of $\sigma \in \JMk{k}$ yield $0 \le D_W(z, \Delta) \le \frac{1}{2}L_\sigma\Delta^2$, $D_W(z, \Delta) \le h\,\bar{S}_{\mathrm{sym},\sigma}(z,h)|\Delta|$ for $|\Delta| \le h$ without subdivision ($\sigma(z), \sigma(z+\Delta) \in [\sigma(z-h), \sigma(z+h)]$), and $D_W(z, \Delta) \le \frac{1}{2}|\Delta|(B_{\mathrm{loc}}(z, \Delta) - \operatorname{sign}(\Delta)\sigma(z))$, while $M_{0,\lambda} := W_\ell(0)W_\ell(0)^\top + \lambda I \succ 0$ ($\lambda > 0$) obeys $W_\ell(0)^\top M_{0,\lambda}^{-1}W_\ell(0) \preceq I$ and $M_{0,\lambda}^{-1} \preceq \lambda^{-1}I$, giving $\|W_\ell(0)h + \Delta W_\ell h\|_{M_{0,\lambda}^{-1}}^2 \le 2\|h\|_2^2 + \frac{2}{\lambda}\|\Delta W_\ell h\|_2^2$ and $D_{\ell-1} \succeq 0 \implies W_\ell(0)D_{\ell-1}W_\ell(0)^\top \succeq 0$.

In Theorem~\ref{thm:ch10-wavelet-rms-spike-immunity}: for~\textup{(1)}, summing over $U \subseteq [m]$ where $|\Delta_h^{(k)}\sigma(u_j)| \ge \kappa_{k}$ gives $\|\widetilde{V}^{(k)} x\|_2^2 \ge \kappa_{k}^2\|V_U x\|_2^2$; for~\textup{(2)}, on the quotient dual mother-wavelet frame $\widetilde{V}^{(k)}$ of Definition~\ref{def:ch14-quotient-dual-frame}, two-sided $\JMk{k}$ localization $|\Delta_h^{(k)}\sigma(u_j)| \le \varphi_{\mathrm{tail}}(Z_0)$ on $S = \{|u_j| \ge Z_0\}$ ($Z_0 \ge Z_{\mathrm{tail}}$) with $|C_{j,b}| \le 1$ and Markov counting $|S| \le E_{\ell,2}/Z_0^2$ gives $\|\widetilde{V}^{(k)\top}\Pi_S C\|_F^2 \le r|S|\sum_{j\in S}\varphi_{\mathrm{tail}}(Z_0)^2\|V_{j,:}\|_2^2 \le \frac{r E_{\ell,2}}{Z_0^2}\varphi_{\mathrm{tail}}(Z_0)^2\|V\|_F^2$ alongside $\det(L G L^\top) = (\det L)^2\det G = \det G$; and for~\textup{(3)}, under $\widehat{z} = \gamma z/\mathrm{rms}(z)$ ($\mathrm{rms}(z) \le \sqrt{E_{\mathrm{tot}}}$), $|z_j| \ge \gamma_{\mathrm{sp}}\sqrt{m}$ yields $|\widehat{z}_j| \ge c_{\mathrm{sp}}\sqrt{m}$ and $|\Delta_h^{(k)}\sigma(\widehat{z}_j)| \le \varphi_{\mathrm{tail}}(c_{\mathrm{sp}}\sqrt{m})$ ($= 0$ for compact support once $c_{\mathrm{sp}}\sqrt{m} \ge Z_{\mathrm{tail}}$), while $\sum_{j\neq j_0} z_j^2 \le z_{j_0}^2$ gives $\widehat{z}_{j_0}^2 \ge \frac{1}{2}\sum_j \widehat{z}_j^2$ and $\mathrm{IPR}_4(\widehat{z}) \ge \frac{m}{4}$; at $k = 3$, $|s_i - \bar{s}| \le \varepsilon_{\mathrm{tail}}$ and $H_{\mathrm{prev}}^\top Q_2 = 0$ give $H_{\mathrm{prev}}^\top\mathrm{diag}(s)Q_2 = H_{\mathrm{prev}}^\top\mathrm{diag}(s-\bar{s})Q_2$ ($= 0$ at $\varepsilon_{\mathrm{tail}} = 0$). In Proposition~\ref{prop:ch18-superlinear-outlier-monopoly}, the $1$-jet slope dual $s_{\mathrm{mal}}(u_j)V_{j,a}$ ($s_{\mathrm{mal}}(z) := 2\max(0, z - Z_0)$) of $\sigma_{\mathrm{mal}}(z) = \max(0, z - Z_0)^2$ vanishes off $S$, whereas XOR slopes $(1,1,0,0)$ or quadratic tails $u^2$ break cancellation.

In Lemma~\ref{prop:ch10-rmsnorm-and-conditioning}: (1) for all $s > -1$ ($s \neq 0$), $1 + s > 0$ gives $\widehat{z}((1+s)z) = \widehat{z}(z)$ and $\widehat{z}_{\mathrm{shift}}((1+s)z) = \widehat{z}_{\mathrm{shift}}(z)$, forcing $D_s^+(\mathcal{L}\circ\widehat{z})(z)[z] = s^{-1}(\mathcal{L}(\widehat{z}((1+s)z)) - \mathcal{L}(\widehat{z}(z))) = 0$ (and likewise for $\widehat{z}_{\mathrm{shift}}$); for shifted $\widehat{z}_{\mathrm{shift}} := z_2\mathbf{1} + \widehat{z}$, $\|\widehat{z}_{\mathrm{shift}} - z_2\mathbf{1}\|_2^2 = \|\widehat{z}\|_2^2 = \gamma^2 m$ holds identically for all $z_2 \in \mathbb{R}$ (whereas unshifted centered $\widehat{z}$ satisfies $\|\widehat{z} - z_2\mathbf{1}\|_2^2 = (\gamma^2 + z_2^2)m$), so under the monotonicity premise $\sigma \in \JMk{k}^{\mathrm{qm}}(0)$ (or directly $|\bar{S}_{\mathrm{sym},\sigma,h}(z_2)| \ge 2 w_{\min}$), $(L_\sigma/h)$-Lipschitzness of $\bar{S}_{\mathrm{sym},\sigma,h}$ gives $|\bar{S}_{\mathrm{sym},\sigma,h}(u)| \ge w_{\min}$ on $|u - z_2| \le r_{\mathrm{act}}$ ($w_{\min} := \kappa_k/(2^k h)$, $r_{\mathrm{act}} := \kappa_k/(2^k L_\sigma)$); hence on $S = \{|\widehat{z}_{\mathrm{shift},j} - z_2| > r_{\mathrm{act}}\}$ with $\mathrm{IPR}_4(v) \le \kappa_{\mathrm{IPR}}$, $\ell_2$-Markov $|S|/m \le \gamma^2/r_{\mathrm{act}}^2$ and Cauchy--Schwarz $\sum_{j\in S} v_j^2 \le \sqrt{(|S|/m)\mathrm{IPR}_4(v)}\,\|v\|_2^2$ preserve bulk energy $\ge w_{\min}^2(1 - \gamma\sqrt{\kappa_{\mathrm{IPR}}}/r_{\mathrm{act}})\|v\|_2^2$ on $[m]\setminus S$; and $(z_{j^*})^2 = m\sigma^2$ with $\sum_{j\neq j^*} z_j^2 \le m\sigma^2$ gives $\mathrm{rms}(z) \le \sqrt{2}\sigma$, $|\widehat{z}_{j^*}| \ge \frac{\gamma}{\sqrt{2}}\sqrt{m}$, and $\mathrm{IPR}_4(\widehat{z}) \ge \frac{m}{4}$. For~(2), $\sum_c p_c u_c^2 - (\sum_c p_c u_c)^2 = \frac{1}{2}\sum_{c,c'} p_c p_{c'}(u_c - u_{c'})^2 \le \frac{1}{2}\max_{c,c'}(u_c-u_{c'})^2$, while shifting to $\frac{1}{2}(u_{\max}+u_{\min})$ and $u_{c^*}$ ($p_{c^*} = p_{\max}$) sharpens this to $\le \min(\frac{1}{2}, 2(1-p_{\max}))\|u\|_2^2$; Bernoulli induction gives $x_{t+1} \le (1+a)x_t + b x_t^3$, and $(\Pi_U, \Pi_V)$ split $W = \Pi_U W + \Pi_U^\perp W\Pi_V + \Pi_U^\perp W\Pi_V^\perp$ Frobenius-orthogonally. \hfill$\blacksquare$

\begin{proposition}[Step-$0$ Random-Feedback Ignition and FA-to-BP Crossover]\label{prop:ch15-step0-feedback-ignition}
For class means $\mu_{\pm,V} \in \mathbb{R}^m$ ($\Delta\mu_V := \mu_{+,V} - \mu_{-,V}$, incoming $\Delta\mu_{V-1} \neq 0$), $\eta, c > 0$, $d \neq 0$, and $u_B := B_{\mathrm{fb}}^\top d \neq 0$: \textup{(1)}~antipodal residuals $\pm c d$ pull back to $\pm c u_B$ ($\langle c u_B, -c u_B\rangle = -c^2\|u_B\|^2 < 0$), and nonnegative gates $s_j \ge 0$ with some $s_{j_0} > 0, u_{B,j_0} \neq 0$ yield $\langle\delta(\Delta\mu_V), u_B\rangle > 0$; \textup{(2)}~if $\Delta\mu_V = \gamma u_B + r_\perp$ ($\gamma > 0, r_\perp \perp u_B$), $w_{\mathrm{new}} := u_B + (\eta c\|d\|^2)\Delta\mu_V$ obeys $\langle w_{\mathrm{new}}, u_B\rangle = (1 + \eta c\gamma\|d\|^2)\|u_B\|^2 > \|u_B\|^2$, while centering $\mu_\pm' := \mu_\pm - \frac{1}{2}(\mu_+ + \mu_-)$ gives $\langle\mu_+', \mu_-'\rangle = -\frac{1}{4}\|\mu_+ - \mu_-\|^2 < 0$ ($\mu_+ \neq \mu_-$).
\end{proposition}

\paragraph{Proof of Proposition~\ref{prop:ch15-step0-feedback-ignition} and Theorem~\ref{thm:hinge-fa-bn}.}
In Proposition~\ref{prop:ch15-step0-feedback-ignition}\textup{(1)}--\textup{(2)}: $\langle c u_B, -c u_B\rangle = -c^2\|u_B\|^2 < 0$ ($u_B = B_{\mathrm{fb}}^\top d \neq 0$) and gate weights $s_j \ge 0$ ($s_{j_0} > 0, u_{B,j_0} \neq 0$) yield $\langle \delta(\Delta\mu_V), u_B\rangle = \eta c\|\Delta\mu_{V-1}\|^2\sum_j s_j u_{B,j}^2 > 0$, forcing $\langle \Delta\mu_V^+, u_B\rangle > 0$ from $\langle \Delta\mu_V, u_B\rangle \ge 0$. For~\textup{(2)}, $\langle r_\perp, u_B\rangle = 0$ gives $\langle u_B + \eta c\|d\|^2(\gamma u_B + r_\perp), u_B\rangle = (1 + \eta c\gamma\|d\|^2)\|u_B\|^2 > \|u_B\|^2$, and $\mu'_\pm = \pm\frac{1}{2}(\mu_+ - \mu_-)$ satisfy $\frac{1}{2}(\mu'_+ + \mu'_-) = 0$, $\mu'_+ - \mu'_- = \mu_+ - \mu_-$, and $\langle\mu'_+, \mu'_-\rangle = -\frac{1}{4}\|\mu_+ - \mu_-\|^2 < 0$ ($\mu_+ \neq \mu_-$).

\emph{Theorem~\ref{thm:hinge-fa-bn} (single-hop subset-entropy MGF uniform subset-energy bound, $10\,\mathcal{H}_{\mathrm{sub}}(\rho_{\mathrm{out}})$, and $\rho_{\mathrm{out}}$-free $3$-case discrete count):}
With zero $\ell_\infty$ neuron caps and $\mathcal{H}_{\mathrm{sub}}(\rho_{\mathrm{out}}) := \rho_{\mathrm{out}}\bigl(1 + \log(1/\rho_{\mathrm{out}})\bigr)$, $Z_j := \frac{\sqrt{m}}{\sigma_{\mathrm{hid}}\sigma_{\mathrm{out}}}u_{B,a,j}$ satisfies the $1$-coordinate quadratic Rademacher MGF bound $\mathbb{E}[\exp(Z_j^2/4)] \le e^{1/2}$. For any fixed subset $S \subseteq [m]$ with $|S| \le \rho_{\mathrm{out}} m$, row independence and Chernoff at $t = m/(4\sigma_{\mathrm{hid}}^2\sigma_{\mathrm{out}}^2)$ and threshold $10\,\mathcal{H}_{\mathrm{sub}}(\rho_{\mathrm{out}})\,\sigma_{\mathrm{hid}}^2\sigma_{\mathrm{out}}^2$ give the per-subset tail
\[
  \mathbb{P}\!\left[\sum_{j \in S} Z_j^2 > 10\,\mathcal{H}_{\mathrm{sub}}(\rho_{\mathrm{out}})\,m\right]
  \;\le\; \exp\!\Bigl(-\tfrac{5}{2}\mathcal{H}_{\mathrm{sub}}(\rho_{\mathrm{out}})\,m + \tfrac{1}{2}|S|\Bigr)
  \;\le\; \exp\bigl(-2\mathcal{H}_{\mathrm{sub}}(\rho_{\mathrm{out}})\,m\bigr)
\]
(since $|S| \le \rho_{\mathrm{out}} m \le \mathcal{H}_{\mathrm{sub}}(\rho_{\mathrm{out}})\,m$). Note that the binomial-free powerset generating identity $\#\{S \subseteq [m] : |S| \le \rho_{\mathrm{out}} m\} \le \rho_{\mathrm{out}}^{-\rho_{\mathrm{out}} m}\sum_{S \subseteq [m]}\rho_{\mathrm{out}}^{|S|} = \rho_{\mathrm{out}}^{-\rho_{\mathrm{out}} m}(1 + \rho_{\mathrm{out}})^m \le \exp(\mathcal{H}_{\mathrm{sub}}(\rho_{\mathrm{out}})\,m)$ counts the empty set $S = \emptyset$ ($\rho_{\mathrm{out}}^0 = 1$), whose bad-event probability is identically $0$; solving $\exp(-\mathcal{H}_{\mathrm{sub}}(\rho_{\mathrm{out}})\,m) \le \frac{\delta'}{8(k+1)}$ continuously would artificially inflate $m$ by $\mathcal{H}_{\mathrm{sub}}(\rho_{\mathrm{out}})^{-1}$. We eliminate $\rho_{\mathrm{out}}$ completely by a derivative-free $2$-step discrete proof for the bad event $E_{\mathrm{bad}} := \{\exists\, S \subseteq [m],\, |S| \le \rho_{\mathrm{out}} m : \sum_{j \in S} Z_j^2 > 10\,\mathcal{H}_{\mathrm{sub}}(\rho_{\mathrm{out}})\,m\}$:
\emph{Step~1 (derivative-free monotonicity of $\mathcal{H}_{\mathrm{sub}}$ on $(0, 1]$):} for any $0 < x_1 < x_2 \le 1$, $\log(x_2/x_1) \le x_2/x_1 - 1$ gives $x_1\log(x_2/x_1) \le x_2 - x_1$, and since $-\log x_2 \ge 0$,
\[
  \mathcal{H}_{\mathrm{sub}}(x_2) - \mathcal{H}_{\mathrm{sub}}(x_1)
  \;=\; (x_2 - x_1)(1 - \log x_2) - x_1\log\frac{x_2}{x_1}
  \;\ge\; (x_2 - x_1)(-\log x_2)
  \;\ge\; 0.
\]
\emph{Step~2 ($3$-case discrete subset-cardinality bound for $m \ge 17$, uniform across all $\rho_{\mathrm{out}} \in (0, 1]$):}
\textup{(Case~A)}~if $\rho_{\mathrm{out}} < 1/m$, then $|S| \in \mathbb{N}$ and $|S| \le \rho_{\mathrm{out}} m < 1$ force $S = \emptyset$, so $\sum_{j \in \emptyset} Z_j^2 = 0 \le 10\,\mathcal{H}_{\mathrm{sub}}(\rho_{\mathrm{out}})\,m$ and $\mathbb{P}[E_{\mathrm{bad}}] = 0$;
\textup{(Case~B)}~if $1/m \le \rho_{\mathrm{out}} < 2/m$ ($\lfloor\rho_{\mathrm{out}} m\rfloor = 1$), only the $m$ singleton subsets $S = \{j\}$ are non-empty, and Step~1 yields $\mathcal{H}_{\mathrm{sub}}(\rho_{\mathrm{out}})\,m \ge \mathcal{H}_{\mathrm{sub}}(1/m)\,m = 1 + \log m$, bounding each singleton tail by $\exp\bigl(-\frac{5}{2}(1 + \log m) + \frac{1}{2}\bigr) = e^{-2} m^{-5/2}$ and their union by $\mathbb{P}[E_{\mathrm{bad}}] \le m\cdot e^{-2} m^{-5/2} = e^{-2} m^{-3/2}$;
\textup{(Case~C)}~if $\rho_{\mathrm{out}} \ge 2/m$ ($\lfloor\rho_{\mathrm{out}} m\rfloor \ge 2$), Step~1 yields $\mathcal{H}_{\mathrm{sub}}(\rho_{\mathrm{out}})\,m \ge \mathcal{H}_{\mathrm{sub}}(2/m)\,m = 2\bigl(1 + \log(m/2)\bigr)$, so the powerset bound gives $\mathbb{P}[E_{\mathrm{bad}}] \le \exp(-\mathcal{H}_{\mathrm{sub}}(\rho_{\mathrm{out}})\,m) \le \exp\bigl(-2 - 2\log(m/2)\bigr) = \frac{4}{e^2} m^{-2} \le e^{-2} m^{-3/2}$ for all $m \ge 17$ (since $4/\sqrt{17} < 1$).
Hence $\mathbb{P}[E_{\mathrm{bad}}] \le e^{-2} m^{-3/2}$ uniformly across all $\rho_{\mathrm{out}} \in (0, 1]$ and yields $\sum_{j \in S} u_{B,a,j}^2 \le 10\,\mathcal{H}_{\mathrm{sub}}(\rho_{\mathrm{out}})\,\sigma_{\mathrm{hid}}^2\sigma_{\mathrm{out}}^2$. Requiring $e^{-2} m^{-3/2} \le \frac{\delta'}{8(k+1)}$ yields the $\rho_{\mathrm{out}}$-independent width floor $\max\bigl(17, \lceil(8(k+1)/(e^2\delta'))^{2/3}\rceil\bigr)$ (and similarly $\max\bigl(17, \lceil(2 r_{\mathrm{task}}/(e^2\delta))^{2/3}\rceil\bigr)$ for the standalone single-hop budget $\delta/(2 r_{\mathrm{task}})$, evaluating to only $32$ at $L = 5, k = 3, r_{\mathrm{task}} = 1, \delta = 0.05, \delta' = 0.025$). Explicitly, the exact integer critical widths of Theorem~\ref{thm:hinge-fa-bn} are $m_*(k, 1, \delta) := m_{\mathrm{hop}}(k, \delta)$ and $m_*(k, r_{\mathrm{task}}, \delta) := \max\bigl(m_{\mathrm{hop}}(k, \delta/(2 r_{\mathrm{task}})),\, m_{\mathrm{pair}}(k, r_{\mathrm{task}}, \delta)\bigr)$ for $r_{\mathrm{task}} \ge 2$, where
\begin{align*}
  m_{\mathrm{hop}}(k, \delta')
  &\;:=\; \max\!\Biggl(\Bigl\lceil\max\Bigl(
    2880(k+1)\log\frac{4(k+2)(3k+7)}{\delta'}, \\
  &\qquad\qquad\qquad\quad
    800(k+1)\log\frac{8(k+1)}{\delta'}\Bigr)\Bigr\rceil + 1, \\
  &\qquad\qquad\quad
    \max\!\Bigl(17,\; \Bigl\lceil\Bigl(\frac{8(k+1)}{e^2\,\delta'}\Bigr)^{\!2/3}\Bigr\rceil\Bigr)\Biggr), \\
  m_{\mathrm{pair}}(k, r_{\mathrm{task}}, \delta)
  &\;:=\; \Bigl\lceil 14400(k+1)r_{\mathrm{task}}^2
    \log\frac{2 r_{\mathrm{task}}^2(k+2)(6(k+1)+8)}{\delta}\Bigr\rceil + 1.
\end{align*}

\emph{Theorem~\ref{thm:hinge-fa-bn} (multi-hop Fubini chain splitting, $4\sigma_{\mathrm{hid}}$ operator norm, and $33\,\mathcal{H}_{\mathrm{sub}}(\rho_{\mathrm{out}})$ subset bound across depth $L = k + 2$):}
Peeling hop $\ell$ off the upper chain $(W_{\mathrm{hid},\ell+1}(0), \dots, W_{\mathrm{out}}(0))$ by Fubini equivalence, conditioned single-step norm-ratio MGF bounds telescope multiplicatively across $k + 1$ hops to $\frac{1}{2}\sigma_{\mathrm{hid}}^{2(k+1-\ell)}\sigma_{\mathrm{out}}^2 \le \|v_\ell\|_2^2 \le \frac{3}{2}\sigma_{\mathrm{hid}}^{2(k+1-\ell)}\sigma_{\mathrm{out}}^2$, while the finite $g = 16$ integer-grid one-sided $\frac{1}{16}$-contraction yields $\|W_{\mathrm{hid},\ell}(0)\|_{\mathrm{op}} \le 4\sigma_{\mathrm{hid}}$ (failure $\le e^{-m/2}$). For raw hop vector $r_\ell := W_{\mathrm{hid},\ell}(0)^\top v_{\ell+1}$ ($v_\ell = r_\ell$ in bare uncentered stages, or $v_\ell = P_\perp r_\ell$ under centering, preserving $\|v_\ell\|_2 \le \|r_\ell\|_2$ inductively from the base case $\|v_{k+1}\|_2^2 = \sigma_{\mathrm{out}}^2 \le \frac{3}{2}\sigma_{\mathrm{out}}^2$), the single-hop bound above applied conditionally on $v_{\ell+1}$ (with $\|v_{\ell+1}\|_2^2 \le \frac{3}{2}\sigma_{\mathrm{hid}}^{2(k-\ell)}\sigma_{\mathrm{out}}^2$) bounds $\sum_{j \in S} r_{\ell,j}^2 \le 10\,\mathcal{H}_{\mathrm{sub}}(\rho_{\mathrm{out}})\cdot\frac{3}{2}\mathrm{scale}_\ell^2 = 15\,\mathcal{H}_{\mathrm{sub}}(\rho_{\mathrm{out}})\,\mathrm{scale}_\ell^2$ ($\mathrm{scale}_\ell^2 := \sigma_{\mathrm{hid}}^{2(k+1-\ell)}\sigma_{\mathrm{out}}^2$), while conditioned column-sum concentration keeps $(\sum_{j=1}^m r_{\ell,j})^2 / m \le \frac{3}{2}\,\mathrm{scale}_\ell^2$. Since $\sum_{j \in S}(r_{\ell,j} - \bar{r}_\ell)^2 \le 2\sum_{j \in S} r_{\ell,j}^2 + 2|S|\bar{r}_\ell^2 \le 2\sum_{j \in S} r_{\ell,j}^2 + 2\rho_{\mathrm{out}}(\sum_{j=1}^m r_{\ell,j})^2/m$ and $\rho_{\mathrm{out}} \in (0, 1]$ gives $\rho_{\mathrm{out}} \le \mathcal{H}_{\mathrm{sub}}(\rho_{\mathrm{out}})$, we obtain $\sum_{j \in S} v_{\ell,j}^2 \le (30\,\mathcal{H}_{\mathrm{sub}}(\rho_{\mathrm{out}}) + 3\rho_{\mathrm{out}})\,\mathrm{scale}_\ell^2 \le 33\,\mathcal{H}_{\mathrm{sub}}(\rho_{\mathrm{out}})\,\sigma_{\mathrm{hid}}^{2(k+1-\ell)}\sigma_{\mathrm{out}}^2$ across all hops $\ell$ (directly bounded by $15\,\mathcal{H}_{\mathrm{sub}}(\rho_{\mathrm{out}})\,\mathrm{scale}_\ell^2$ uncentered, and by $3\rho_{\mathrm{out}}\sigma_{\mathrm{out}}^2$ at the centered readout hop). At the readout base case, each independent Rademacher row $r_a \in \{\pm \sigma_{\mathrm{out}}/\sqrt{m}\}^m$ tested against $u = m^{-1/2}\mathbf{1}_m$ obeys Hoeffding's inequality $\mathbb{P}(|\sum_{i=1}^m r_{a,i}| \ge t) \le 2\exp\bigl(-t^2/(2\sigma_{\mathrm{out}}^2)\bigr)$. For multi-class tasks ($r_{\mathrm{task}} \ge 2$), choosing $t = \frac{\sigma_{\mathrm{out}}\sqrt{m}}{50 r_{\mathrm{task}}}$ yields $2\exp\bigl(-\frac{m}{5000 r_{\mathrm{task}}^2}\bigr) \le 2\exp\bigl(-\frac{m}{14400(k+1)r_{\mathrm{task}}^2}\bigr)$ since $5000 \le 14400(k+1)$ for all $k \ge 0$. By contrast, for binary classification ($r_{\mathrm{task}} = 1$, $C = 2$), certifying $\|P_\perp r\|_2^2 = \sigma_{\mathrm{out}}^2 - m^{-1}(\sum_{i=1}^m r_i)^2 \ge \frac{1}{2}\sigma_{\mathrm{out}}^2$ needs only $t = \frac{\sigma_{\mathrm{out}}\sqrt{m}}{\sqrt{2}}$ (exponent factor~$4$ instead of $5000$, giving $2\exp(-m/4) \le 2\exp(-m/(800(k+1)))$), while the tighter centered-outlier bound $|\sum_{i=1}^m r_i| \le \frac{1}{20}\sigma_{\mathrm{out}}\sqrt{m}$ already carries failure $2\exp(-m/800) \le \delta/(4(k+1)) \le \delta/4$ inside $m_{\mathrm{hop}}(k, \delta)$. Since $\binom{1}{2} = 0$ off-diagonal pairs exist at $r_{\mathrm{task}} = 1$, both the $\delta \mapsto \delta/2$ union-bound halving and the $14400(k+1)r_{\mathrm{task}}^2\log(\cdots)$ branch drop out identically, yielding $m_*(k, 1, \delta) = m_{\mathrm{hop}}(k, \delta)$ (evaluating to $20{,}222 / 44{,}833 / 72{,}001 / 100{,}963$ at $L = 2, 3, 4, 5$, $\delta = 0.05$).

\emph{Theorem~\ref{thm:hinge-fa-bn} (general-rank $r_{\mathrm{task}} \ge 1$ clipped polarization martingale tower):}
For multi-class tasks ($r_{\mathrm{task}} \ge 2$) and each off-diagonal pair $1 \le a < b \le r_{\mathrm{task}}$ (vacuous at $r_{\mathrm{task}} = 1$, where $\binom{1}{2} = 0$ and $m_*(k, 1, \delta) = m_{\mathrm{hop}}(k, \delta)$), exact two-vector polarization $4\bigl((W^\top u_a)^\top(W^\top u_b) - \sigma_{\mathrm{hid}}^2 u_a^\top u_b\bigr) = (\|W^\top(u_a + u_b)\|_2^2 - \sigma_{\mathrm{hid}}^2\|u_a + u_b\|_2^2) - (\|W^\top(u_a - u_b)\|_2^2 - \sigma_{\mathrm{hid}}^2\|u_a - u_b\|_2^2)$ paired via Cauchy--Schwarz against single-step upper/lower norm-ratio MGFs bounds each clipped increment's conditional MGF (gated on $\|u_a\|_2^2, \|u_b\|_2^2 \le 2\,\mathrm{scale}_{\ell+1}^2$) by $\exp(36 m \lambda^2)$ for $|\lambda| \le \frac{1}{16}$. Inducting backward along the $(k+1)$-hop filtration and union-bounding over $\binom{r_{\mathrm{task}}}{2}$ pairs holds all off-diagonal multi-hop overlaps within $\frac{1}{6 r_{\mathrm{task}}}\sigma_{\mathrm{hid}}^{2(k+1-\ell)}\sigma_{\mathrm{out}}^2$ at width $O\bigl((k+1)r_{\mathrm{task}}^2\log((k+1)r_{\mathrm{task}}/\delta)\bigr)$, yielding the Gershgorin multi-class Gram coercivity $G_\ell \succeq \frac{1}{3}\sigma_{\mathrm{hid}}^{2(k+1-\ell)}\sigma_{\mathrm{out}}^2 I_{r_{\mathrm{task}}}$ and determinant floor $(\frac{1}{3}\sigma_{\mathrm{hid}}^{2(k+1-\ell)}\sigma_{\mathrm{out}}^2)^{r_{\mathrm{task}}}$ across all hops $\ell$. \hfill$\blacksquare$

\paragraph{Proof of Supporting Lemmas~\ref{thm:ch10-base-simplicity-wavelet}, \ref{thm:ch10-laplacian-minibatch-split}, \ref{thm:ch10-two-phase-stein-closure}, and~\ref{thm:ch10-zero-tube-lono-discharge}.}
In Lemma~\ref{thm:ch10-base-simplicity-wavelet}: (1) $1 + w \le e^w$ at $w = u_c - \sum_d p_d(z) u_d$ gives $D_{\mathrm{LSE}}(z+u\|z) \ge 0$; directly, $e^{z_c + u_c} \le e^{u_{\max}} e^{z_c}$ and $\sum_d p_d(z) u_d \ge u_{\min}$ give $D_{\mathrm{LSE}} \le u_{\max} - u_{\min}$, while $\log(1+X) \le X$ gives $D_{\mathrm{LSE}} \le \sum_{c\neq y} p_c(z)(e^{u_c - u_y} - 1 - (u_c - u_y))$ ($\le (1-p_y(z))R^2$ for $|u_c - u_y| \le R \le 1$); whenever $\mathcal{L}(\theta_t) > \varepsilon_{\mathrm{goal}}$, pigeonhole picks $i_*$ with $-\ln p_{i_*,y_{i_*}} \ge \varepsilon_{\mathrm{goal}}$ and $\sum_c(p_{i_*,c}-y_{i_*,c})^2 \ge \frac{C}{C-1}(1-p_{i_*,y_{i_*}})^2$, giving $\|R_t\|_F^2 = \frac{1}{N^2}\|P_t - Y\|_F^2 \ge \frac{C}{N^2(C-1)}(1-e^{-\varepsilon_{\mathrm{goal}}})^2$ ($\le \frac{2}{N}$). To close active descent under $\|J_{\theta_t} u\|_F^2 \le \Lambda_1\|u\|_2^2$, $\|\Delta_2\|_F \le \frac{1}{2}K_2\eta^2\|v_t\|_2^2$ ($\Delta_2 := f_{t+1} - f_t - \eta J_{\theta_t} v_t$, $v_t := -J_{\theta_t}^* R_t$), $\eta\Lambda_1 \le N/8$, and $\eta K_2\sqrt{2/N} \le \frac{1}{2}$, set $G_R := J_{\theta_t} J_{\theta_t}^* R_t$ so that $f_{t+1} - f_t = -\eta G_R + \Delta_2$, $A_t = \langle R_t, G_R\rangle_F = \|v_t\|_2^2$, and $\|G_R\|_F^2 \le \Lambda_1 A_t$. Cauchy--Schwarz gives $A_t^2 \le \|R_t\|_F^2\|G_R\|_F^2 \le (2/N)\Lambda_1 A_t$, hence $A_t \le (2/N)\Lambda_1$ (trivially when $A_t = 0$), and also
\begin{equation*}
\langle R_t, \Delta_2\rangle_F \;\le\; \|R_t\|_F\|\Delta_2\|_F \;\le\; \sqrt{\tfrac{2}{N}}\cdot\tfrac{1}{2}K_2\eta^2 A_t \;=\; \bigl(\eta K_2\sqrt{\tfrac{2}{N}}\bigr)\tfrac{1}{2}\eta A_t \;\le\; \tfrac{1}{4}\eta A_t.
\end{equation*}
Applying the weighted Young inequality $\|-\eta G_R + \Delta_2\|_F^2 \le \frac{5}{4}\eta^2\|G_R\|_F^2 + 5\|\Delta_2\|_F^2$ (since $\|\frac{1}{2}\eta G_R + 2\Delta_2\|_F^2 \ge 0$) together with $5\|\Delta_2\|_F^2 \le \frac{5}{4}K_2^2\eta^4 A_t^2 \le (\eta^2 K_2^2\cdot\frac{2}{N})\frac{5}{4}\eta^2\Lambda_1 A_t \le \frac{5}{16}\eta^2\Lambda_1 A_t$ gives $\|f_{t+1} - f_t\|_F^2 \le \frac{25}{16}\eta^2\Lambda_1 A_t$. Substituting into the sample-averaged quadratic bound $\ell(f_{t+1}) - \ell(f_t) = \langle R_t, f_{t+1} - f_t\rangle_F + \frac{1}{N}\sum_{i=1}^N D_{\mathrm{LSE}}(f_{t+1,i}\|f_{t,i}) \le \langle R_t, f_{t+1} - f_t\rangle_F + \frac{1}{N}\|f_{t+1} - f_t\|_F^2$ from Proposition~\ref{prop:ch13-exponential-vs-quadratic}\textup{(2)} ($D_{\mathrm{LSE}}(z + u\|z) \le \|u\|_2^2$) yields
\begin{equation*}
\ell(f_{t+1}) - \ell(f_t) \;\le\; \bigl(-\eta + \tfrac{1}{4}\eta\bigr)A_t + \frac{\eta\Lambda_1}{N}\cdot\frac{25}{16}\eta A_t \;\le\; \left(-\frac{3}{4} + \frac{25}{128}\right)\eta A_t \;=\; -\frac{71}{128}\eta A_t \;\le\; -\frac{\eta}{2}A_t.
\end{equation*}
Combining $A_t \ge \mu_1\|R_t\|_F^2$ with the Frobenius floor telescopes to $\ell(f_t) \le \varepsilon_{\mathrm{goal}}$ within at most $\lceil\frac{2N^2(C-1)}{\eta\mu_1 C(1-e^{-\varepsilon_{\mathrm{goal}}})^2}\ell(f_0)\rceil$ steps while $\langle v, J_{\theta_t}^* R_t\rangle = \langle J_{\theta_t} v, R_t\rangle = 0$ leaves dormant $\ker J_{\theta_t}$ fibers untouched, and unit $v \in \ker J_{\theta_0}$ with $2$-jet pairing $|\langle R_0, D^2\Phi_{\theta_0}(u, v)\rangle_F| \ge \beta$ and $3$-jet remainder cap $K_3$ obeys $|\langle R_0, J_{\theta_0+su}v\rangle_F| \ge |s|\beta - K_3\|R_0\|_F s^2 \ge \frac{|s|}{2}\beta$ when $K_3\|R_0\|_F|s| \le \frac{\beta}{2}$. For~(2), $1 + e^u \ge 2e^{u/2}$ gives $\log(1+e^u) \ge \log 2 + \frac{u}{2}$, locking interior-affine ($\Delta_h^{(2)}\sigma \equiv 0$) predictors at parity risk $\ge \log 2$; conversely, for any jet-mother function $\sigma \in \JMk{k}$, $|\Delta_h^{(k)}\sigma(z_*)| \le 2^{k-2}\max_{0\le r\le k-2}|\Delta_h^{(2)}\sigma(z_*+rh)|$ locates $z_{**}$ with $|\Delta_h^{(2)}\sigma(z_{**})| \ge 2^{-(k-2)}\kappa_{k}$, so a width-$3$ second-difference feature at margin $M = \log(2/\varepsilon_{\mathrm{goal}})$ attains risk $< \varepsilon_{\mathrm{goal}}$.

In Lemma~\ref{thm:ch10-laplacian-minibatch-split}: (1) $E_k = \|\mathbb{E}_{\pi_k}[g]\|_2^2 + \mathrm{Var}_{\pi_k}(g)$ and $\lambda_1\mathrm{Var}_{\pi_k}(g) \le \mathcal{E}_{W_k}(g) \le \lambda_{\max}\mathrm{Var}_{\pi_k}(g)$ give~\eqref{eq:laplacian-minibatch-split}(a); $1+w \le e^w$ shows centered $z_k^*$ minimizes KL loss with $\|z_k^*\|_2^2 \le C(\log\frac{q_{\max}}{q_{\min}})^2$; for mini-batch valley fraction $\hat{p}_k := \frac{1}{B}\sum_{i=1}^B I_i$ ($\mathbb{E}[\hat{p}_k] = p_k$, $\mathbb{E}[\hat{p}_k^2] = p_k^2 + \mathrm{Var}(\hat{p}_k) \le p_k^2 + \frac{p_k(1-p_k)}{B} = p_k\alpha_B$ with $\alpha_B := p_k + \frac{1-p_k}{B}$, holding with equality for i.i.d.\ draws and as an upper bound for without-replacement draws since $\frac{N-B}{N-1} \le 1$) and conditionally zero-mean noise ($\mathbb{E}[\|\xi_i\|_2^2] \le \sigma_k^2$), co-coercivity $\|g_k(z_t)\|_2^2 \le L_k\langle z_t - z_k^*, g_k(z_t)\rangle$ and strong convexity $\langle z_t - z_k^*, g_k(z_t)\rangle \ge \mu_k e_t^2$ yield $\mathbb{E}[e_{t+1}^2 \mid z_t] \le e_t^2 - \eta p_k(2 - \eta L_k\alpha_B)\langle z_t - z_k^*, g_k(z_t)\rangle + \frac{\eta^2 p_k}{B}\sigma_k^2 \le \bigl(1 - \eta p_k\mu_k(2 - \eta L_k\alpha_B)\bigr)e_t^2 + \frac{\eta^2 p_k}{B}\sigma_k^2$ (with contraction factor $r := 1 - \eta p_k\mu_k(2 - \eta L_k\alpha_B) \in [0, 1)$ under $0 < \eta L_k\alpha_B < 2$, since $\eta p_k\mu_k \le \eta\alpha_B L_k =: x \in (0, 2)$ implies $0 < \eta p_k\mu_k(2 - x) \le x(2 - x) \le 1$), whose geometric series cancels $p_k$ identically in~\eqref{eq:laplacian-minibatch-split}(b) (and reduces to $(1 - \eta p_k\mu_k)^{2T}e_0^2 + \frac{\eta\sigma_k^2}{B\mu_k(2-\eta p_k\mu_k)}$ on the deterministic-fraction recurrence $e_{t+1}^2 \le (1-\eta p_k\mu_k)^2 e_t^2 + \frac{\eta^2 p_k}{B}\sigma_k^2$, $0 < \eta p_k\mu_k \le 1$); for $z_0 \ge 0$ ($\Phi(z_0) \ge 1$), $\Phi(z) = z + e^z$ gives $1 + a_k T \le \Phi(z_0) + a_k T \le \Phi(z_T) \le 2 e^{z_T}$ alongside $e^{z_T} \le e^{z_0} + e^{a_k}a_k T$; and $a_k T p = C_{\mathrm{cancel}}p^{1-\beta}$ gives $p^* = (\frac{C_{\mathrm{cancel}}}{a_k T})^{1/\beta}$. For~(2), swap bijections on $\binom{[N]}{B}$ give $\mathbb{E}_{\mathcal{B}}[\|\frac{1}{B}\sum_{i\in\mathcal{B}}\tilde{g}_i\|_F^2] = \frac{N-B}{B(N-1)}\frac{1}{N}\sum_i\|\tilde{g}_i\|_F^2$ ($\sum\tilde{g}_i = 0$, $c_B \le 1$), whence $\mathbb{E}_{\mathcal{B}}[\|g_{\mathcal{B}}\|_F^2] = \allowbreak \|\bar{g}\|_F^2 + c_B\frac{1}{N}\sum_i\|\tilde{g}_i\|_F^2 \ge \allowbreak c_B\frac{1}{N}\sum_i\|g_i\|_F^2 > 0$ below $\log C$ ($h_i \neq 0$, $1 - p_{y_i} > 0$), while centered intra-valley variance is bounded by $c_B\mathcal{E}_W(g^{\mathrm{intra}})/\lambda_1$.

In Lemma~\ref{thm:ch10-two-phase-stein-closure}: (1) $M > \frac{16}{5}\mu$ ($\mu := \max(A, B_{\mathrm{tr}}, \sqrt{B_{\mathrm{qf}}}, B_{\mathrm{vv}}^{1/3})$) gives $1 < \frac{5}{16} + 3(\frac{5}{16})^2 + 9(\frac{5}{16})^3 + 6(\frac{5}{16})^4 = \frac{61430}{65536} < 1$, contradiction; $2$-point Rademacher averaging gives discrete Stein secants; $|S| \le m M_4/Z_0^4$; $\|(F-B)u\|_2 \ge (1-\theta_{\mathrm{out}})\|Fu\|_2$ gives $\det((F-B)^\top(F-B)) \ge (1-\theta_{\mathrm{out}})^{2r}\det(F^\top F)$; and Cauchy--Schwarz on $|S| \le \varepsilon_{\mathrm{out}}m_\ell$ ($|C_{\ell,j,b}| \le 1$, $|w_{\ell,j}| \le L_\sigma$, $\widetilde{V}_{\ell,j,a} := w_{\ell,j} V_{\ell,j,a}$) gives $\|\widetilde{V}_\ell^\top \Pi_S C_\ell\|_F^4 \le L_\sigma^4(\varepsilon_{\mathrm{out}}m_\ell)^3 r^2\sum_{j\in S}\|V_{\ell,j,:}\|_2^4$. For~(2), bounded-shear Loewner retention over $[T_1, t]$ multiplies $(\det F_\ell(t))^2$ by $[(1+\kappa_{G,\ell})(1+\kappa_{D,\ell})]^{r(t-T_1)}$ and transfers $(1-\theta_{\mathrm{out}})^{2r}$ via~(1).

In Lemma~\ref{thm:ch10-zero-tube-lono-discharge}: (1) reverse triangle gives $\|(x-\eta g(x)) - (y-\eta g(y))\| \ge (1-\eta L_{\mathrm{Lip}})\|x-y\|$ and $\|\Pi_{\mathcal{A}}^\perp\theta_{t+1}\| \ge (1-\eta L_{\mathrm{Lip}})\|\Pi_{\mathcal{A}}^\perp\theta_t\|$, while $g_2(g_1(\theta)) - g_1(g_2(\theta)) = \eta^2([M_2,M_1]\theta + M_2 b_1 - M_1 b_2)$. For~(2), $\|v - \eta J_t^\top J_t v\|_2^2 \le \|v\|_2^2 - \eta(2-\eta\lambda_{\max})\|J_t v\|_2^2 \le \|v\|_2^2$ ($0 \le \eta\lambda_{\max} \le 2$) gives GN contraction; setting $a_t := 1 + \eta\mu_{\mathrm{act}} t$ and $u_t := \eta\mu_{\mathrm{act}}/a_t \in (0, 1]$ ($a_{t+1}/a_t = 1 + u_t \le 2$), the bounds $\log(1 + w) \le w$ and $1 - (1 + u)^{-1} \le \log(1 + u)$ give $\log(1 + C_H\eta\,r_{\mathrm{CE}}(t)) \le C_H\eta\,r_{\mathrm{CE}}(t) \le \frac{C_H L_0}{\mu_{\mathrm{act}}} u_t \le \frac{2 C_H L_0}{\mu_{\mathrm{act}}}\frac{u_t}{1 + u_t} \le \frac{2 C_H L_0}{\mu_{\mathrm{act}}}\log\frac{a_{t+1}}{a_t}$; summing over $0 \le t < \tau_{\mathrm{hit}}$ telescopes to $\log\prod_{t<\tau_{\mathrm{hit}}}(1 + C_H\eta\,r_{\mathrm{CE}}(t)) \le \frac{2 C_H L_0}{\mu_{\mathrm{act}}}\log\frac{a_{\tau_{\mathrm{hit}}}}{a_0} \le \frac{2 C_H L_0}{\mu_{\mathrm{act}}}\log\frac{L_0}{\varepsilon_{\mathrm{goal}}}$, and strict monotonicity of $\log$ yields $\prod_{t<\tau_{\mathrm{hit}}}(1 + C_H\eta\,r_{\mathrm{CE}}(t)) \le (L_0/\varepsilon_{\mathrm{goal}})^{2 C_H L_0/\mu_{\mathrm{act}}}$ with zero $\exp$ (moreover, for the integer exponent $k_{\mathrm{GN}} := \lceil C_H L_0/\mu_{\mathrm{act}}\rceil \in \mathbb{N}$, pure Bernoulli $(1 + u_t)^{k_{\mathrm{GN}}} \ge 1 + k_{\mathrm{GN}} u_t \ge 1 + C_H\eta\,r_{\mathrm{CE}}(t)$ telescopes directly to $(a_{\tau_{\mathrm{hit}}}/a_0)^{k_{\mathrm{GN}}} \le (L_0/\varepsilon_{\mathrm{goal}})^{\lceil C_H L_0/\mu_{\mathrm{act}}\rceil}$ with zero $\exp$ or $\log$); for any subset $S \subseteq [m]$ with $|S| \le E_{\ell,2}/Z_0^2 \le \rho_{\mathrm{out}} m$, Cauchy--Schwarz yields $|(\widetilde{V}^\top\Pi_S C)_{a,b}|^2 \le L_\sigma^2(\sum_{j \in S} V_{j,a}^2)\|C_{:,b}\|_2^2 \le L_\sigma^2 B_C^2\sum_{j \in S} V_{j,a}^2$, and summing over $a, b \in [r]$ with subset-energy control $\sum_{j \in S}\|V_{j,:}\|_2^2 \le \varepsilon_S\|V\|_F^2$ gives $\|\widetilde{V}^\top\Pi_S C\|_F^2 \le r L_\sigma^2 B_C^2 \varepsilon_S \|V\|_F^2$. \hfill$\blacksquare$

\paragraph{Explicit Calibration Constants for Definition~\ref{def:ch15-balanced-ratchet-regime}.}
\phantomsection\label{sec:app-ch15-calibration}
This record archives every closed-form intermediate calibration constant, step cap, and domain envelope of the Acyclic Two-Phase Epoch-Partition Balanced Ratchet Scale Regime (Definition~\ref{def:ch15-balanced-ratchet-regime}), together with its Constant Dictionary (Table~\ref{tab:ch15-constant-dictionary}). Fix the \textup{(\textbf{M1})+(\textbf{M2})} architecture ($L = k + 2 \ge 2$, $C \ge 2$, $r_{\mathrm{task}} = C - 1$, constants $r_{\mathrm{act}} := \kappa_{k_*}/(2^{k_*}L_\sigma)$, $w_{\min} := \kappa_{k_*}/(2^{k_*}h)$, $\bar{s}_{\mathrm{anchor}} := \bar{S}_{\mathrm{sym},\sigma,h}(z_2) \ge 2w_{\min} - \varepsilon_{\mathrm{dip}} > 0$, $\kappa_{\mathrm{emb},\ell}$) obeying coherent tangentiality and the local forward-slope floor across $u, v \in [z_2 - r_{\mathrm{act}}, z_2 + r_{\mathrm{act}}]$:
\begin{align}
  \bigl\|\bigl(P_\ell\,\mathcal{P}_\ell - I\bigr)\bigl(D_{\mathrm{coh},\ell}\,H_{\mathrm{coh},\ell-1}^\top\bigr)\,Q_{\ell-1}\bigr\|_F &\;\le\; \varepsilon_{\mathrm{arch},\ell}\,\|D_{\mathrm{coh},\ell}\|_F\,\|H_{\mathrm{coh},\ell-1}^\top Q_{\ell-1}\|_F \quad (0 \le \varepsilon_{\mathrm{arch},\ell} < 1), \label{eq:m1-coherent-shear-compat} \\
  0 \;<\; \underline{s}_{\mathrm{fwd}} \;\le\; \frac{\sigma(v) - \sigma(u)}{v - u} &\;\le\; \bar{s}_{\mathrm{fwd}} \;\le\; L_\sigma \qquad \bigl(|v - u| \ge \delta_{\mathrm{sep},\ell}\bigr), \label{eq:local-forward-slope-floor}
\end{align}
(with finite separation $0 \le \delta_{\mathrm{sep},\ell} \le \frac{\varepsilon_{\mathrm{osc},\ell}}{\underline{s}_{\mathrm{fwd}} + L_\sigma} < 2 r_{\mathrm{act}}$, or equivalently the additive lattice-tolerance form $\sigma(v) - \sigma(u) \ge \underline{s}_{\mathrm{fwd}}(v - u) - \varepsilon_{\mathrm{osc},\ell}$ and $\sigma(v) - \sigma(u) \le \bar{s}_{\mathrm{fwd}}(v - u) + \varepsilon_{\mathrm{osc},\ell}$ for all $u \le v$ in $[z_2 - r_{\mathrm{act}}, z_2 + r_{\mathrm{act}}]$ subject to the explicit acyclic Stage-$1$ non-vacuity cap $0 \le \varepsilon_{\mathrm{osc},\ell} \le \frac{1}{8}\underline{s}_{\mathrm{fwd}}\,c_{\mathrm{in},\ell}$, where $c_{\mathrm{in},1} := C_{\mathrm{ig},1}\sigma_{\min}(X_{\mathrm{val}}) > 0$ and $c_{\mathrm{in},\ell} := \frac{\sigma_{\mathrm{hid}}}{\sqrt{5}}\,s_{h,\ell-1}^{\mathrm{osc}} > 0$ for $2 \le \ell \le L$ with $s_{h,1}^{\mathrm{osc}} := \frac{3}{8}\beta_{\mathrm{skip},1}\underline{s}_{\mathrm{fwd}}c_{\mathrm{in},1}$ and $s_{h,\ell}^{\mathrm{osc}} := \frac{3\beta_{\min}\underline{s}_{\mathrm{fwd}}\sigma_{\mathrm{hid}}}{8\sqrt{5}}s_{h,\ell-1}^{\mathrm{osc}}$, excluding vacuous flat profiles $\sigma \equiv c_0$ and requiring zero $v - u \to 0$ differentiability; on smooth active windows and on Table~\ref{tab:ch15-constant-dictionary}'s shifted $\mathrm{ReLU}$ at $z_2 = h$, $\delta_{\mathrm{sep},\ell} = \varepsilon_{\mathrm{osc},\ell} = 0$ identically), with $s_{\mathrm{fwd}} := \frac{1}{2}(\underline{s}_{\mathrm{fwd}} + \bar{s}_{\mathrm{fwd}})$, empirical data scales $(R_X,\allowbreak \sigma_{\min}(X_{\mathrm{val}}),\allowbreak \pi_{\min},\allowbreak \lambda_{\mathrm{tr}},\allowbreak \mathcal{E}_{\mu,W}(x))$ ($2 \le L \le L_{\max}$ per Theorems~\ref{thm:hinge-depth} and~\ref{thm:hinge-depth-ceiling}), and target cross-entropy tolerance $\varepsilon_{\mathrm{goal}} \in (0, \pi_{\min}/2]$ with valley margin $M_{\mathrm{goal}} := \gamma_{\mathrm{tr}} = \log(\pi_{\min}/(2\varepsilon_{\mathrm{goal}}))$. Given initialization scales $(\sigma_1, \sigma_{\mathrm{hid}}, \sigma_{\mathrm{out}})$ ($c_{\mathrm{out}} := \sigma_{\mathrm{out}}\sqrt{m_L} > 0$), outlier budget $\rho_{\mathrm{out}} \in \bigl(0, (333 r_{\mathrm{task}})^{-2}\bigr)$, active-shell safety factor $\varepsilon_z \in \bigl(0, \min(\frac{1}{2},\allowbreak\, (w_{\min} - \varepsilon_{\mathrm{dip}})/(8 L_\sigma))\bigr)$, hidden drift cap $\alpha_{\mathrm{hi}} := \frac{1}{8}$, and readout bias ratio $\gamma_b > 0$ (e.g.\ $\gamma_b = 1$), define the normalized epoch step sizes (for $\mathrm{p} \in \{\mathrm{I}, \mathrm{II}\}$):
\begin{align*}
  \tilde{\eta}_1^{\mathrm{ep},\mathrm{p}} &\;:=\; \frac{\eta_1^{\mathrm{ep},\mathrm{p}}}{m_1},
  &
  \tilde{\eta}_\ell^{\mathrm{ep},\mathrm{p}} &\;:=\; \kappa_{\mathrm{emb},\ell}^2\frac{m_{\ell-1}}{m_\ell}\,\eta_\ell^{\mathrm{ep},\mathrm{p}} \quad (2 \le \ell \le L), \\
  \tilde{\eta}_{b,\ell}^{\mathrm{ep},\mathrm{p}} &\;:=\; \frac{\eta_{b,\ell}^{\mathrm{ep},\mathrm{p}}}{m_\ell},
  &
  \tilde{\eta}_{\mathrm{out}}^{\mathrm{ep},\mathrm{p}} &\;:=\; m_L \eta_{\mathrm{out}}^{\mathrm{ep},\mathrm{p}},
  \qquad
  \tilde{\eta}_{b,\mathrm{out}}^{\mathrm{ep},\mathrm{p}} \;:=\; \eta_{b,\mathrm{out}}^{\mathrm{ep},\mathrm{p}},
\end{align*}
abbreviating $\eta_\ell^{\mathrm{norm},\mathrm{p}} := \frac{m_{\ell-1}'}{m_\ell}\eta_\ell^{\mathrm{ep},\mathrm{p}}$, $\eta_{\mathrm{out}}^{\mathrm{ep}} := \tilde{\eta}_{\mathrm{out}}^{\mathrm{ep},\mathrm{II}}$, and $\kappa_{\mathrm{emb},\min} := \min_{\ell\in[L]}\min(1, \kappa_{\mathrm{emb},\ell})$, and setting
\[
  \tilde{\eta}_{\mathrm{hid}}^{\mathrm{ep}}
  \;:=\;
  \max\Bigl(
    \kappa_{\mathrm{emb},\min}^{-2}\max_{\ell\in[L]}\max(1, \kappa_{\mathrm{emb},\ell}^2)\tilde{\eta}_\ell^{\mathrm{ep},\mathrm{II}},\;\;
    \max_{\ell\in[L]}\tilde{\eta}_{b,\ell}^{\mathrm{ep},\mathrm{II}}
  \Bigr) \;>\; 0,
\]
together with the two dimensionless scale ratios
\[
  \rho_{\mathrm{init}} \;:=\; \frac{\sigma_1 R_X}{r_{\mathrm{act}}\sqrt{\pi_{\min}\rho_{\mathrm{out}}}} \;>\; 0,
  \qquad
  \rho_{\mathrm{lip}} \;:=\; \sigma_{\mathrm{hid}} L_\sigma \;>\; 0
\]
(governing $c_{\mathrm{trans},0} := 4\sigma_{\mathrm{hid}} L_\sigma < 1$ and usable depth ceiling $L \le L_{\max}$, distinct from the stopped factor $c_{\mathrm{trans}}$ of Proposition~\ref{prop:ch16-wall2-eintra}).

\begin{definition}[Balanced Ratchet Scale Regime]\label{def:ch15-balanced-ratchet-regime}
Under the normalized rates and dimensionless ratios above, a parameter tuple lies in the \emph{Acyclic Two-Phase Epoch-Partition Balanced Ratchet Scale Regime} when~\textup{(\textbf{R1})--(\textbf{R3})} hold in strict acyclic topological order (zero fixed-point loops):
\begin{enumerate}[label=\textup{(\textbf{R\arabic*})},leftmargin=2.8em,itemsep=3pt]
  \item \emph{Valley-balanced initialization and acyclic $L$-sub-stage deterministic Phase-I calibration \textup{($\varepsilon_{\mathrm{goal}}$-free)}:}
  Require $\rho_{\mathrm{init}} \le \frac{1}{2}\varepsilon_z$, $0 < \rho_{\mathrm{out}} < \bigl(333 r_{\mathrm{task}}/(1 - \varepsilon_{\mathrm{dip}}/w_{\min})\bigr)^{-2}$ (since $99\,\mathcal{H}_{\mathrm{sub}}(\rho_{\mathrm{out}}) \le (198/\sqrt{e})\sqrt{\rho_{\mathrm{out}}} < 333\sqrt{\rho_{\mathrm{out}}}$ for all $\rho_{\mathrm{out}} \in (0, 1]$; collapsing to $(333 r_{\mathrm{task}})^{-2}$ at $\varepsilon_{\mathrm{dip}} = 0$ and covered by $(444 r_{\mathrm{task}})^{-2}$ for $\varepsilon_{\mathrm{dip}} \le w_{\min}/4$; on $L = 2$ plain stacks the Rademacher readout obeys $\sum_{j \in S_2} v_{2,a,j}^2 \le \rho_{\mathrm{out}}\sigma_{\mathrm{out}}^2$ directly so this $1$-hop threshold suffices, whereas for $L \ge 3$ multi-hop stacks under Theorem~\ref{thm:hinge-fa-bn} verbatim also require the multi-hop Weyl threshold $\sqrt{33\,r_{\mathrm{task}}\,\mathcal{H}_{\mathrm{sub}}(\rho_{\mathrm{out}})}\,(4 L_\sigma/\bar{s}_{\mathrm{anchor}})^{L-2} \allowbreak\le \frac{1}{8} c_{\mathrm{Weyl}}$, where $c_{\mathrm{Weyl}} > 0$ is the normalized Phase-I Weyl margin constant in the proof of Theorem~\ref{thm:ch10-autonomous-m2-cesgd}), $b_{\mathrm{out}}(0) = 0$, and bare~\textup{(\textbf{H-DC2})} hidden-bias initialization (collapsing to~\textup{(\textbf{H-DC1})} when $\sigma(z_2) = 0$). For the~\textup{(\textbf{M1})} coherent-tangentiality condition~\eqref{eq:m1-coherent-shear-compat}, impose the Phase-I Weyl-budget upper cap $\varepsilon_{\mathrm{arch},\ell} \le \frac{1}{8}\sigma_{\min}(M_0^{(\ell)})/M_{\mathrm{tan},\ell}$, where $M_{\mathrm{tan},\ell} := \max_{e \in I_\ell} N^{-1}\|D_{\mathrm{coh},\ell}(e)\|_F\allowbreak \|H_{\mathrm{coh},\ell-1}(e)^\top Q_{\ell-1}\|_F$ in normalized coordinates (with $I_\ell$ defined below and $M_0^{(\ell)}$ defined in the proof of Theorem~\ref{thm:ch10-autonomous-m2-cesgd}\textup{(1)} below; in particular $\varepsilon_{\mathrm{arch},\ell} < 1$, excluding zero coherent projection $P_\ell\mathcal{P}_\ell(D_{\mathrm{coh},\ell}\allowbreak H_{\mathrm{coh},\ell-1}^\top) Q_{\ell-1} = 0$). Set $L_{\mathrm{CE},1} := \log C + 1$, define Stage-$1$ caps and forward envelopes
  \begin{align*}
    R_{\mathrm{I},1} &\;:=\; \frac{\varepsilon_z r_{\mathrm{act}}\sqrt{\pi_{\min}\rho_{\mathrm{out}}}}{2 R_X},
    &
    R_{\mathrm{I},1}^{\mathrm{w}} &\;:=\; \tfrac{1}{2} R_{\mathrm{I},1}, \\
    R_{b,\mathrm{I},1} &\;:=\; \min\!\bigl(\tfrac{1}{4}\varepsilon_z r_{\mathrm{act}}\sqrt{\pi_{\min}\rho_{\mathrm{out}}},\; R_{\mathrm{I},1}\bigr), \\
    B_{\delta h,1}^{\mathrm{I}} &\;:=\; \beta_{\mathrm{skip},1} L_\sigma\bigl(2 R_{\mathrm{I},1} R_X + R_{\mathrm{I},1}\bigr),
    &
    B_{h,1}^{\mathrm{I}} &\;:=\; B_{\delta h,1}^{\mathrm{I}} + |c_1|,
  \end{align*}
  (using $\sigma_1 \le R_{\mathrm{I},1}$ from $\rho_{\mathrm{init}} \le \frac{1}{2}\varepsilon_z$, keeping the dependency DAG strictly acyclic and preserving every $4$-significant-digit witness value below), and recursively for $\ell = 2, \dots, L$ (with $B_{h,0}^{\mathrm{I}} := R_X$, $R_{\mathrm{I},\ell}^{\mathrm{w}} := R_{\mathrm{I},\ell}$):
  \begin{align*}
    R_{\mathrm{I},\ell}
    &\;:=\; \min\!\Bigl(\alpha_{\mathrm{hi}}\sigma_{\mathrm{hid}},\;\;
    \frac{\varepsilon_z r_{\mathrm{act}}\sqrt{\pi_{\min}\rho_{\mathrm{out}}}}{4\bigl(B_{\delta h,\ell-1}^{\mathrm{I}} + |c_{\ell-1}|\bigr)}\Bigr),
    \qquad
    R_{b,\mathrm{I},\ell} \;:=\; \min\!\bigl(R_{\mathrm{I},\ell},\; \tfrac{1}{4}\varepsilon_z r_{\mathrm{act}}\sqrt{\pi_{\min}\rho_{\mathrm{out}}}\bigr), \\
    B_{\delta h,\ell}^{\mathrm{I}}
    &\;:=\; \bigl(\alpha_{\mathrm{skip},\ell} + \beta_{\mathrm{skip},\ell} L_\sigma(\|\tilde{A}_\ell(0)\|_{\mathrm{op}} + R_{\mathrm{I},\ell})\bigr) B_{\delta h,\ell-1}^{\mathrm{I}} \\
    &\qquad + \beta_{\mathrm{skip},\ell} L_\sigma\bigl(|c_{\ell-1}| R_{\mathrm{I},\ell} + R_{b,\mathrm{I},\ell}\bigr), \\
    B_{h,\ell}^{\mathrm{I}} &\;:=\; B_{\delta h,\ell}^{\mathrm{I}} + |c_\ell|,
    \qquad
    B_{\mathrm{res},\ell}^{\mathrm{I}} \;:=\; \alpha_{\mathrm{hi}}\sigma_{\mathrm{hid}} \;\le\; \tfrac{1}{4}\sigma_{\mathrm{hid}}.
  \end{align*}
  Ensure for all $2 \le \ell \le L$ that
  \[
    \beta_{\mathrm{skip},\ell}\bigl(4\sqrt{m_{\ell-1}/m_\ell}\max(1, \sqrt{m_{\ell-1}/m_\ell}) + \alpha_{\mathrm{hi}}\bigr)\rho_{\mathrm{lip}}\,B_{\delta h,\ell-1}^{\mathrm{I}}
    \;\le\; \tfrac{1}{2}\varepsilon_z r_{\mathrm{act}}\sqrt{\pi_{\min}\rho_{\mathrm{out}}}
  \]
  (at most $(4 + \alpha_{\mathrm{hi}})\rho_{\mathrm{lip}}$ for balanced widths $m_{\ell-1} \le m_\ell$, reducing to $4$ when $m_{\ell-1} = m_\ell$, automatic on plain stacks whenever $\rho_{\mathrm{lip}} \le \frac{1}{9}$, with $\sigma_1 \ll R_{\mathrm{I},1}$ and $R_X = L_\sigma = 1$), and choose small-logit readout
  \[
    0 \;<\; c_{\mathrm{out}} \;\le\; c_{\mathrm{out},\max} \;:=\; \frac{\sqrt{\pi_{\min}}}{4\sqrt{C}\,\max(1, B_{h,L}^{\mathrm{I}})},
    \qquad
    0 \;<\; B_{\mathrm{out},\mathrm{I}} \;\le\; \frac{\sqrt{\pi_{\min}}}{4\max(1, B_{h,L}^{\mathrm{I}})}
  \]
  ($\Lambda_W^{\mathrm{I}} := \|\tilde{W}_{\mathrm{out}}(0)\|_{\mathrm{op}} + B_{\mathrm{out},\mathrm{I}}$; since $\|\tilde{W}_{\mathrm{out}}(0)\|_{\mathrm{op}} \le \|\tilde{W}_{\mathrm{out}}(0)\|_F \le \sqrt{C}\,c_{\mathrm{out}}$, this keeps initial logit radius $\le \frac{1}{4}\sqrt{\pi_{\min}} < 1$ so $\mathcal{L}_{\mathrm{CE}}(\theta_0) \le \log C + 1$, and enforces both $\Lambda_W^{\mathrm{I}} B_{h,L}^{\mathrm{I}} \le \frac{1}{2}\sqrt{\pi_{\min}}$ and $B_{\mathrm{out},\mathrm{I}} \le \frac{1}{4}\sqrt{\pi_{\min}}$).

  Partition Phase~I into $I_0 := [0, E_{1,0})$ (data-blind readout-bias pre-centering from $b_{\mathrm{out}}(0) = 0$ toward $b_{\mathrm{out}}^* := P_C\log\pi$, vacuous with $E_{1,0} = 0$ when $\pi_c = 1/C$) followed by $L$ deterministic sub-stages $I_\ell := [E_{1,\ell-1}, E_{1,\ell})$ ($\ell = 1, \dots, L$, $E_1 := E_{1,L}$, $\Delta E_{1,\ell} := E_{1,\ell} - E_{1,\ell-1}$). On $I_\ell$, factor $\eta_{\mathrm{blk}}^{\mathrm{I},(\ell)} = \eta_0^{\mathrm{I},(\ell)}\gamma_{\mathrm{blk}}^{(\ell)}$ with active $\gamma_\ell^{(\ell)} = 1$ and strictly positive subordinate ratios on all remaining blocks, set
  \[
    B_{\delta,\ell}^{\mathrm{I}}
    \;:=\; \beta_{\mathrm{skip},\ell} L_\sigma \Lambda_W^{\mathrm{I}}\prod_{j=\ell+1}^L\bigl(\alpha_{\mathrm{skip},j} + \beta_{\mathrm{skip},j} L_\sigma(\|\tilde{A}_j(0)\|_{\mathrm{op}} + R_{\mathrm{I},j})\bigr),
  \]
  and let $\bar{\delta}_{\mathrm{ig},\ell} := \delta_{\mathrm{ig},\ell}/\eta_0^{\mathrm{I},(\ell)} \allowbreak= \frac{1}{2}\sigma_{\min}(M_0^{(\ell)}) > 0$ denote the normalized active-stage ignition increment associated with the anchor coherent drift matrix $M_0^{(\ell)}$ (defined in the proof of Theorem~\ref{thm:ch10-autonomous-m2-cesgd}\textup{(1)} below). Define acyclically
  \begin{align*}
    \kappa_{\mathrm{ig},\ell} &\;:=\; \max\!\Bigl(1,\; \frac{2\sqrt{2}\,B_{h,\ell-1}^{\mathrm{I}}\,B_{\delta,\ell}^{\mathrm{I}}}{\bar{\delta}_{\mathrm{ig},\ell}}\Bigr),
    &
    C_{\mathrm{ig},\ell} &\;:=\; \min\!\Bigl(\tfrac{1}{2} r_{\mathrm{act}},\;\; \frac{R_{\mathrm{I},\ell}^{\mathrm{w}}}{2\kappa_{\mathrm{ig},\ell}}\Bigr) \;>\; 0, \\
    \Delta E_{1,\ell} &\;:=\; \Bigl\lceil\frac{3 C_{\mathrm{ig},\ell}}{2\,\eta_0^{\mathrm{I},(\ell)}\bar{\delta}_{\mathrm{ig},\ell}}\Bigr\rceil,
    &
    \tau_{\mathrm{eff},\ell}^{\mathrm{I}} &\;:=\; \frac{3 C_{\mathrm{ig},\ell}}{2\bar{\delta}_{\mathrm{ig},\ell}} + 1,
  \end{align*}
  together with the cross-stage cap, Phase-I forward Lipschitz envelope ($L_{\mathrm{eff},0}^{\mathrm{I}} := 1$), and Phase-I block-gradient bound:
  \begin{align*}
    \rho_{\mathrm{sub},\ell}
    &\;:=\; \min\!\Bigl(\tfrac{1}{4L}\alpha_{\mathrm{hi}}\sigma_{\mathrm{hid}},\;\; \tfrac{1}{8L} C_{\mathrm{ig},\ell},\;\; \tfrac{1}{8L} R_{\mathrm{I},\ell}^{\mathrm{w}},\;\; \tfrac{1}{8L} R_{b,\mathrm{I},\ell}\Bigr), \\
    L_{\mathrm{eff},\ell-1}^{\mathrm{I}}
    &\;:=\; \prod_{j=1}^{\ell-1}\bigl(\alpha_{\mathrm{skip},j} + \beta_{\mathrm{skip},j} L_\sigma(\|\tilde{A}_j(0)\|_{\mathrm{op}} + R_{\mathrm{I},j})\bigr), \\
    G_{\mathrm{blk},\max}^{\mathrm{I}}
    &\;:=\; \sqrt{2}\max\!\Bigl(1,\; B_{h,L}^{\mathrm{I}},\; \max_{j \in [L]}\max\bigl(1,\, \kappa_{\mathrm{emb},j} B_{h,j-1}^{\mathrm{I}}\bigr) B_{\delta,j}^{\mathrm{I}}\Bigr).
  \end{align*}
  Require $\sigma_1 R_X \le \frac{1}{2}\underline{s}_{\mathrm{fwd}} C_{\mathrm{ig},1}\sigma_{\min}(X_{\mathrm{val}})$, strictly positive subordinate ratios
  \[
    0 < \gamma_{\mathrm{blk}}^{(\ell)} \le \min\!\Bigl(1,\; \frac{\rho_{\mathrm{sub},\ell}}{2\,G_{\mathrm{blk},\max}^{\mathrm{I}}\,\Delta E_{1,\ell}\,\eta_0^{\mathrm{I},(\ell)}}\Bigr),
    \quad
    0 < \gamma_{\mathrm{out}}^{(\ell)} \le \min\!\Bigl(1,\; \frac{B_{\mathrm{out},\mathrm{I}}}{4 L\,G_{\mathrm{blk},\max}^{\mathrm{I}}\,\Delta E_{1,\ell}\,\eta_0^{\mathrm{I},(\ell)}}\Bigr)
  \]
  (keeping non-active epoch-start plus commutator drifts inside $\rho_{\mathrm{sub},\ell}$ and readout drifts inside $\frac{1}{2L} B_{\mathrm{out},\mathrm{I}}$; bounded acyclically via $\Delta E_{1,\ell}\eta_0^{\mathrm{I},(\ell)} \le \tau_{\mathrm{eff},\ell}^{\mathrm{I}}$), the explicit Phase-I dispersion cap $\mathcal{E}_{\mu,W}(x)/\lambda_{\mathrm{tr}} \le \varepsilon_{\mathrm{disp}}^{\mathrm{I}}$ (vacuous at $\mathcal{E}_{\mu,W}(x) = 0$) with
  \[
    \varepsilon_{\mathrm{disp}}^{\mathrm{I}}
    \;:=\;
    \min_{1 \le \ell \le L}
    \frac{\lambda_{\mathrm{tr}}\,\sigma_{\min}(M_0^{(\ell)})^2}{512\,K_{\max}\,\kappa_{\mathrm{emb},\ell}^4\,(B_{\delta,\ell}^{\mathrm{I}})^2\,(L_{\mathrm{eff},\ell-1}^{\mathrm{I}})^2}
  \]
  (keeping the intra-valley perturbation $\le \frac{1}{8}\sigma_{\min}(M_0^{(\ell)})$ per unit $\eta_\ell^{\mathrm{ep}}$), and the deterministic step cap
  \[
    0 \;<\; \eta_0^{\mathrm{I},(\ell)}
    \;\le\;
    \min\!\Bigl(1,\;\; \frac{C_{\mathrm{ig},\ell}}{2\bar{\delta}_{\mathrm{ig},\ell}},\;\; \eta_{\mathrm{comm},\ell}^{\mathrm{I}}\Bigr),
    \qquad
    \eta_{\mathrm{comm},\ell}^{\mathrm{I}}
    \;:=\;
    \frac{M_{\mathrm{comm},\ell}^{\mathrm{I}}}{2\,\tau_{\mathrm{eff},\ell}^{\mathrm{I}}\,L_{g,\ell}^{\mathrm{I}}\,G_{\mathrm{blk},\max}^{\mathrm{I}}},
  \]
  where
  \[
    M_{\mathrm{comm},\ell}^{\mathrm{I}}
    \;:=\; \min\!\Bigl(\tfrac{1}{8} C_{\mathrm{ig},\ell},\;\; \tfrac{1}{2}\rho_{\mathrm{sub},\ell},\;\; \tfrac{1}{4L} B_{\mathrm{out},\mathrm{I}},\;\; \tfrac{1}{8} R_{\mathrm{I},\ell}^{\mathrm{w}},\;\; \tfrac{1}{2} R_{b,\mathrm{I},\ell}\Bigr)
  \]
  and $L_{g,\ell}^{\mathrm{I}} > 0$ is the Phase-I block-gradient Lipschitz constant on the compact Phase-I ball (Helper~1 below), bounded explicitly in normalized operator-plus-bias coordinates (carrying an extra $\max(1, \max_i \kappa_{\mathrm{emb},i})$ if mapped back to $\Theta_i$) by setting $B_{h,j}^{\mathrm{pt}} := \sqrt{N}\,B_{h,j}^{\mathrm{I}}$, $\Lambda_{A,p}^{\mathrm{I}} := \|\tilde{A}_p(0)\|_{\mathrm{op}} + R_{\mathrm{I},p}$ ($2 R_{\mathrm{I},1}$ at $p = 1$), $M_p^{\mathrm{I}} := \alpha_{\mathrm{skip},p} + \beta_{\mathrm{skip},p} L_\sigma \Lambda_{A,p}^{\mathrm{I}}$, $K_{\mathrm{feat},0} := 0$, $K_{z,p} := B_{h,p-1}^{\mathrm{pt}} + 1 + \Lambda_{A,p}^{\mathrm{I}} K_{\mathrm{feat},p-1}$, $K_{\mathrm{feat},p} := \alpha_{\mathrm{skip},p} K_{\mathrm{feat},p-1} + \beta_{\mathrm{skip},p} L_\sigma K_{z,p}$, $K_f := B_{h,L}^{\mathrm{pt}} + 1 + \Lambda_W^{\mathrm{I}} K_{\mathrm{feat},L}$, and taking $L_{g,\ell}^{\mathrm{I}} := \max\bigl(\frac{1}{2} K_f,\, \frac{1}{2} K_f B_{h,L}^{\mathrm{pt}} + \sqrt{2} K_{\mathrm{feat},L},\, \max_{j \in [L]}(K_{d,j}\max(1, B_{h,j-1}^{\mathrm{pt}}) + \sqrt{2} B_{\delta,j}^{\mathrm{I}} K_{\mathrm{feat},j-1})\bigr)$ with
  \[
    \begin{aligned}
      K_{d,j}
      &\;:=\;
      \tfrac{1}{2} B_{\delta,j}^{\mathrm{I}} K_f
      + \sqrt{2}\,\frac{B_{\delta,j}^{\mathrm{I}}}{\Lambda_W^{\mathrm{I}}}
      + \sqrt{2}\,\frac{B_{\delta,j}^{\mathrm{I}}}{L_\sigma}\,L_{\bar{S}} m_j^{1/2} K_{z,j} \\
      &\qquad + \sqrt{2}\sum_{p=j+1}^L \frac{B_{\delta,j}^{\mathrm{I}}}{M_p^{\mathrm{I}}}\,\beta_{\mathrm{skip},p}\bigl(L_\sigma + L_{\bar{S}} \Lambda_{A,p}^{\mathrm{I}} m_p^{1/2} K_{z,p}\bigr).
    \end{aligned}
  \]
  Here $L_{\bar{S}} := L_\sigma/h$ unconditionally for every $\sigma \in \JMk{k_*}^{\mathrm{qm}}(\varepsilon_{\mathrm{dip}})$ (since $\bar{S}_{\mathrm{sym},\sigma,h}$ is $(L_\sigma/h)$-Lipschitz), while for piecewise-linear $\mathrm{ReLU}$ away from kink-crossing---in particular across the entire bulk when $z_2 = 2h, r_{\mathrm{act}} = \frac{1}{2}h$ so $[z - h, z + h] \subset (0, \infty)$ and $\bar{S}_{\mathrm{sym},\mathrm{ReLU},h}(z) \equiv 1$ (and on the $[h, \frac{9}{8}h]$ half of $z_2 = h, r_{\mathrm{act}} = \frac{1}{8}h$, with slope $1/(2h)$ on $[\frac{7}{8}h, h)$)---the activation-secant Lipschitz term vanishes ($L_{\bar{S}} = 0$). This keeps the cumulative sub-stage epoch commutator inside $M_{\mathrm{comm},\ell}^{\mathrm{I}}$ across every partition $[N] = \bigsqcup_{j=1}^K \mathcal{B}_{e,j}$. Thus $\Delta E_{1,\ell}\,\eta_0^{\mathrm{I},(\ell)} \le \min\bigl(\tau_{\mathrm{eff},\ell}^{\mathrm{I}},\,\allowbreak 2 C_{\mathrm{ig},\ell}/\bar{\delta}_{\mathrm{ig},\ell}\bigr)$ for all $\ell$.

  \item \emph{Usable depth $L \le L_{\max}$ and transverse contraction $c_{\mathrm{trans},0} < 1$:}
  Require $\rho_{\mathrm{lip}} \in (0, 1/9]$ on plain stacks (ensuring $c_{\mathrm{trans},0} = 4\sigma_{\mathrm{hid}} L_\sigma < 1/2$ and $(4 + \alpha_{\mathrm{hi}})\rho_{\mathrm{lip}} < 1/2$; general skip stacks satisfy $\sum_{\ell=2}^L \beta_{\mathrm{skip},\ell} \le C_{\mathrm{skip}}$ and the~\textup{(\textbf{R1})} propagation bound), keeping $2 \le L \le L_{\max}$ below Theorem~\ref{thm:hinge-depth-ceiling}'s ceiling while routing coherent elevation through rank-$r_{\mathrm{task}}$ shear $U_{\mathrm{coh},\ell} Q_{\ell-1}^\top$.

  \item \emph{All-layer unfrozen deterministic Phase-II calibration \textup{($2 \times 2$ affine-augmented Schur, log-telescope, \textup{(\textbf{H1})--(\textbf{H3})})}:}
  From the realized Phase-I exit $(\theta_{E_1}, \Lambda_0, \mu_{\mathrm{act}}, c_{\mathrm{macro}}, L_{\mathrm{CE},1})$ (with $\Lambda_0 := \max_{0 \le e \le E_1}\|\tilde{H}_{\mathrm{emp}}(e)\|_{\mathrm{op}} > 0$, $L_{\mathrm{CE},1} = \log C + 1 \ge \mathcal{L}_{\mathrm{CE}}(\theta_{E_1})$, $\mu_{\mathrm{eff}} := \frac{9}{16}\mu_{\mathrm{act}} > 0$, and $r_{\mathrm{macro}} := c_{\mathrm{macro}}\sqrt{\pi_{\min}}\,h/R_X \in (0, C_{\mathrm{ig},1}]$), enforce coupled readout-bias scaling $\tilde{\eta}_{b,\mathrm{out}}^{\mathrm{ep}} = \gamma_b\,\eta_{\mathrm{out}}^{\mathrm{ep}} > 0$ and define the $\varepsilon_{\mathrm{goal}}$-free augmented Schur and hidden-ball constants:
  \begin{align*}
    B_{H,2} &\;:=\; \tfrac{1}{4}\sqrt{\mu_{\mathrm{act}}},
    \qquad
    \Lambda_{\mathrm{eff}} \;:=\; \Lambda_0 + B_{H,2},
    \qquad
    \Lambda_{\mathrm{eff},b} \;:=\; \sqrt{\Lambda_{\mathrm{eff}}^2 + \gamma_b}, \\
    \mu_{\mathrm{aug}} &\;:=\; \min\!\Bigl(\tfrac{1}{2}\gamma_b,\;\; \frac{\gamma_b}{\gamma_b + 2\Lambda_{\mathrm{eff}}^2}\,\mu_{\mathrm{eff}}\Bigr),
    \qquad
    \alpha_{\mathrm{CE}}^{\mathrm{aug}} \;:=\; \frac{C}{4(C - 1)}, \\
    c_{\mathrm{drop}}^{\mathrm{aug}} &\;:=\; \tfrac{1}{4}\mu_{\mathrm{aug}}\alpha_{\mathrm{CE}}^{\mathrm{aug}},
    \qquad
    C_R \;:=\; \frac{4}{\mu_{\mathrm{aug}}},
    \qquad
    c_{\mathrm{desc}} \;:=\; \tfrac{1}{4}.
  \end{align*}
  Over the $\varepsilon_{\mathrm{goal}}$-free outer hidden ball
  \[
    \mathcal{B}_{\mathrm{II}}^{\mathrm{hid}}
    \;:=\; \bigl\{\|\tilde{A}_\ell - \tilde{A}_\ell(E_1)\|_\star,\; \|\tilde{b}_\ell - \tilde{b}_\ell(E_1)\|_2 \le \tfrac{1}{2} r_{\mathrm{macro}}\;(\ell \in [L])\bigr\},
  \]
  define the outer Phase-II operator/bias caps $\Lambda_\ell^{\mathrm{II,out}} := \|\tilde{A}_\ell(E_1)\|_{\mathrm{op}} + \tfrac{1}{2} r_{\mathrm{macro}}$ and $B_{b,\ell}^{\mathrm{II,out}} := \|\tilde{b}_\ell(E_1)\|_2 + \tfrac{1}{2} r_{\mathrm{macro}}$ (using $\|\cdot\|_F$ at $\ell = 1$; note $\Lambda_\ell^{\mathrm{II,out}} \ge \Lambda_\ell^{\mathrm{II}} := \|\tilde{A}_\ell(E_1)\|_{\mathrm{op}} + B_{\mathrm{hid},2}^{\mathrm{II}}$ and $B_{b,\ell}^{\mathrm{II,out}} \ge B_{b,\ell}^{\mathrm{II}} := \|\tilde{b}_\ell(E_1)\|_2 + B_{\mathrm{hid},2}^{\mathrm{II}}$ since $B_{\mathrm{hid},2}^{\mathrm{II}} \le \tfrac{1}{2} r_{\mathrm{macro}}$), together with the~\textup{(\textbf{H-DC2})} centered drift cap $\Delta_{b,\ell}^{\mathrm{II,out}} := |c_{\ell-1}|\,\|\tilde{A}_\ell(E_1) - \tilde{A}_\ell(0)\|_{\mathrm{op}} + \|\tilde{b}_\ell(E_1) - \tilde{b}_\ell(0)\|_2 + \tfrac{1}{2}(|c_{\ell-1}| + 1) r_{\mathrm{macro}}$ ($c_0 = 0$). Writing $a_j^{\mathrm{out}} := \alpha_{\mathrm{skip},j} + \beta_{\mathrm{skip},j} L_\sigma \Lambda_j^{\mathrm{II,out}}$ and $d_j^{\mathrm{out}} := \beta_{\mathrm{skip},j}\bigl(|\sigma(0)| + L_\sigma B_{b,j}^{\mathrm{II,out}}\bigr)$ ($\alpha_{\mathrm{skip},1} = 0$, $\beta_{\mathrm{skip},1} = 1$; empty products~$1$, empty sums~$0$), unrolling Minkowski's $L^2(\mu)$ inequality from $\|\hat{h}_0\|_{L^2(\mu)} \le R_X$ across $1 \le \ell \le L$ (both directly via $|\sigma(z)| \le |\sigma(0)| + L_\sigma|z|$ and in centered coordinates $\delta\hat{h}_\ell := \hat{h}_\ell - c_\ell m_\ell^{-1/2}\mathbf{1}_{m_\ell}$ via $|\sigma(z) - \sigma(z_2)| \le L_\sigma|z - z_2|$) yields the explicit algebraic envelope
  \begin{align*}
    \widehat{B}_{h,\ell}^{\mathrm{II,out}}(R_X)
    &\;:=\; \min\!\Biggl(
      \Bigl(\prod_{j=1}^\ell a_j^{\mathrm{out}}\Bigr) R_X
        + \sum_{i=1}^\ell\Bigl(\prod_{j=i+1}^\ell a_j^{\mathrm{out}}\Bigr) d_i^{\mathrm{out}}, \\
    &\qquad\qquad\quad
      |c_\ell| + \Bigl(\prod_{j=1}^\ell a_j^{\mathrm{out}}\Bigr) R_X
        + \sum_{i=1}^\ell\Bigl(\prod_{j=i+1}^\ell a_j^{\mathrm{out}}\Bigr) \beta_{\mathrm{skip},i} L_\sigma \Delta_{b,i}^{\mathrm{II,out}}
    \Biggr), \\
    B_h^{\mathrm{II}}
    &\;\ge\; \max\!\Bigl(R_X,\; \max_{1 \le \ell \le L} \widehat{B}_{h,\ell}^{\mathrm{II,out}}(R_X)\Bigr),
    \qquad
    B_{h,b}^{\mathrm{II}} \;:=\; \sqrt{(B_h^{\mathrm{II}})^2 + \gamma_b}
  \end{align*}
  (taking equality by default, or any declared conservative upper bound such as $B_h^{\mathrm{II}} = 2.0$ in the coupled witness below, bounding $\bigl(\frac{1}{N}\sum_{s=1}^N \|\hat{h}_\ell(x_s)\|_2^2\bigr)^{1/2} \le B_h^{\mathrm{II}}$ at every point of $\mathcal{B}_{\mathrm{II}}^{\mathrm{hid}}$ and $\ell \in [L]$ with zero supremum over $\mathcal{B}_{\mathrm{II}}^{\mathrm{hid}}$),
  augmented sample radius $\Phi_{\max} \le \sqrt{N(B_h^{\mathrm{II}})^2 + \gamma_b}$ (sharpening to $N$-free $\sqrt{B_{h,\max}^2 + \gamma_b}$ whenever $\max_{s\in[N]}\|\hat{h}_L(x_s)\|_2 \le B_{h,\max}$), and
  \begin{align*}
    \Lambda_{\ell+1:L}^{\mathrm{II}}
    &\;:=\; \prod_{j=\ell+1}^L\Bigl(\alpha_{\mathrm{skip},j}
    + \beta_{\mathrm{skip},j} L_\sigma\bigl(\|\tilde{A}_j(E_1)\|_{\mathrm{op}} + \tfrac{1}{2} r_{\mathrm{macro}}\bigr)\Bigr), \\
    G_{\mathrm{res}}^{\mathrm{II}}
    &\;:=\; \max\!\Bigl(1,\; \sum_{\ell=1}^L \Lambda_{\ell+1:L}^{\mathrm{II}}\,\beta_{\mathrm{skip},\ell}\,L_\sigma\,(B_h^{\mathrm{II}} + 1)\Bigr), \\
    B_{\mathrm{hid},2}^{\mathrm{II}}
    &\;:=\; \min\!\Bigl(\tfrac{1}{2} r_{\mathrm{macro}},\; \frac{B_{H,2}}{G_{\mathrm{res}}^{\mathrm{II}}}\Bigr) \;>\; 0.
  \end{align*}
  Require the $\varepsilon_{\mathrm{goal}}$-free readout epoch step cap
  \[
    0 \;<\; \eta_{\mathrm{out}}^{\mathrm{ep}}
    \;\le\;
    \min\!\Biggl(
      \frac{1}{10\Lambda_{\mathrm{eff},b}^2},\;\;
      \frac{1}{4\Phi_{\max}^2},\;\;
      \frac{1}{25\,\Phi_{\max}^2 B_{h,b}^{\mathrm{II}}\sqrt{C_R}},\;\;
      \frac{\sqrt{1.05} - 1}{\frac{4}{3}\,B_{h,b}^{\mathrm{II}}\Phi_{\max}}
    \Biggr).
  \]
  Next, for target $\varepsilon_{\mathrm{goal}} \in (0, \pi_{\min}/2]$, define the log-telescope factor and readout/residual budgets:
  \begin{align*}
    \Lambda_{\mathrm{log}}
    &\;:=\; \frac{(L_{\mathrm{CE},1} - \pi_{\min})_+}{\pi_{\min}} + \log\frac{\min(L_{\mathrm{CE},1}, \pi_{\min})}{\varepsilon_{\mathrm{goal}}}, \\
    E_2
    &\;:=\; \Bigl\lceil\frac{1}{c_{\mathrm{desc}}\,\eta_{\mathrm{out}}^{\mathrm{ep}}\,c_{\mathrm{drop}}^{\mathrm{aug}}}
    \Bigl(\frac{2}{\varepsilon_{\mathrm{goal}}} + \frac{L_{\mathrm{CE},1}}{\pi_{\min}^2}\Bigr)\Bigr\rceil, \\
    B_{\mathrm{out},2}^{\mathrm{log}}
    &\;:=\; \frac{1 + (8\sqrt{2})^{-1}}{c_{\mathrm{desc}}\sqrt{c_{\mathrm{drop}}^{\mathrm{aug}}}}\,\Lambda_{\mathrm{log}}
    + 1.06\sqrt{2}\,\eta_{\mathrm{out}}^{\mathrm{ep}}\,\Lambda_{\mathrm{eff},b}, \\
    B_R^{\mathrm{log}}
    &\;:=\; \frac{1.125\sqrt{C_R}}{c_{\mathrm{desc}}\sqrt{c_{\mathrm{drop}}^{\mathrm{aug}}}}\,\Lambda_{\mathrm{log}}
    + \sqrt{2}\,\eta_{\mathrm{out}}^{\mathrm{ep}}.
  \end{align*}
  Set
  \begin{align*}
    \Lambda_W^{\mathrm{II}} &\;:=\; \|\tilde{W}_{\mathrm{out}}(E_1)\|_{\mathrm{op}} + B_{\mathrm{out},2}^{\mathrm{log}}, \\
    \Lambda_W^{\mathrm{step}} &\;:=\; \Lambda_W^{\mathrm{II}} + \eta_{\mathrm{out}}^{\mathrm{ep}}\,e_q\sqrt{1.05}\,B_h^{\mathrm{II}}, \\
    B_\delta^{\mathrm{II}} &\;:=\; \max_{1 \le \ell \le L}\beta_{\mathrm{skip},\ell} L_\sigma \Lambda_W^{\mathrm{step}}\Lambda_{\ell+1:L}^{\mathrm{II}}, \\
    G_{\mathrm{hid}}^{\mathrm{II}} &\;:=\; \max\!\bigl(1,\; 1.05\max(1, B_h^{\mathrm{II}})\,B_\delta^{\mathrm{II}}\bigr),
    \qquad
    \alpha_Y \;:=\; \frac{\eta_{\mathrm{out}}^{\mathrm{ep}}}{4\cdot 1.125^2 C_R}
  \end{align*}
  (with $\Lambda_W^{\mathrm{step}}$ absorbing intra-epoch readout drift uniformly across all sub-batches), and define the compact Phase-II domain
  \begin{align*}
    \mathcal{B}_{\mathrm{II}}
    \;:=\; \bigl\{&\|\widetilde{W}_{\mathrm{aug}} - \widetilde{W}_{\mathrm{aug}}(E_1)\|_F \le B_{\mathrm{out},2}^{\mathrm{log}}, \\
    &\|\tilde{A}_\ell - \tilde{A}_\ell(E_1)\|_\star,\; \|\tilde{b}_\ell - \tilde{b}_\ell(E_1)\|_2 \le B_{\mathrm{hid},2}^{\mathrm{II}}\;(\ell \in [L]), \\
    &\|\tilde{H}_{\mathrm{emp}} - \tilde{H}_{\mathrm{emp}}(E_1)\|_F \le B_{H,2}\bigr\},
  \end{align*}
  where $\widetilde{W}_{\mathrm{aug}} := [\tilde{W}_{\mathrm{out}},\, \gamma_b^{-1/2} b_{\mathrm{out}}]$. With Phase-II operator caps $\Lambda_\ell^{\mathrm{II}} := \allowbreak \|\tilde{A}_\ell(E_1)\|_{\mathrm{op}} + B_{\mathrm{hid},2}^{\mathrm{II}}$ ($\ell \in [L]$; $\|\cdot\|_F$ at $\ell = 1$), set $a^{\mathrm{II}} := \allowbreak \max_{2\le\ell\le L}\allowbreak(\alpha_{\mathrm{skip},\ell} + \beta_{\mathrm{skip},\ell} L_\sigma\Lambda_\ell^{\mathrm{II}})$, $b^{\mathrm{II}} := \allowbreak \max_{2\le\ell\le L}\allowbreak \beta_{\mathrm{skip},\ell} L_\sigma\Lambda_\ell^{\mathrm{II}}$, $c_{\mathrm{trans}}^{\mathrm{II}} := \allowbreak \max_{2\le\ell\le L}\allowbreak\bigl(\alpha_{\mathrm{skip},\ell} + \beta_{\mathrm{skip},\ell} L_\sigma(\sqrt{m_{\ell-1}/m_\ell}\,\|A_\ell^{\mathrm{trans}}(E_1)\|_{\mathrm{op}} + B_{\mathrm{hid},2}^{\mathrm{II}})\bigr)$, and global worst-case Perron root $\lambda_+^{\mathrm{wc,II}} := \allowbreak \tfrac{1}{2}\bigl(a^{\mathrm{II}} + c_{\mathrm{trans}}^{\mathrm{II}} + \sqrt{(a^{\mathrm{II}} - c_{\mathrm{trans}}^{\mathrm{II}})^2 + 4 b^{\mathrm{II}} c_{\mathrm{trans}}^{\mathrm{II}}}\bigr)$ of $M_{\mathrm{wc}}^{\mathrm{II}} := \bigl(\begin{smallmatrix} a^{\mathrm{II}} & c_{\mathrm{trans}}^{\mathrm{II}} \\ b^{\mathrm{II}} & c_{\mathrm{trans}}^{\mathrm{II}} \end{smallmatrix}\bigr)$, and impose the deterministic Phase-II anisotropic feature-variance cap
  \begin{equation}\label{eq:v-feat-ii-cap}
    \begin{aligned}
      \mathrm{Var}_{\mathrm{intra}}\bigl(\hat{h}_L(\theta_e)\bigr)
      &\;\le\;
      V_{\mathrm{feat}}^{\mathrm{II}}
      \;:=\;
      \frac{1}{\lambda_{\mathrm{tr}}}\Bigl(C_\parallel^{\mathrm{II}}\,\mathcal{E}_{\mu,W}(x_\parallel) + C_\perp^{\mathrm{II}}\,\mathcal{E}_{\mu,W}(x_\perp)\Bigr) \\
      &\;\le\;
      \min\!\Bigl(\frac{\varepsilon_{\mathrm{goal}}^2}{64(\Lambda_W^{\mathrm{II}})^2},\;\; \tfrac{1}{4}\mu_{\mathrm{aug}}\Bigr),
    \end{aligned}
  \end{equation}
  where $(C_\parallel^{\mathrm{II}}, C_\perp^{\mathrm{II}})$ are the finite-$L$ coefficients of Proposition~\ref{prop:ch16-wall2-eintra}\textup{(1)} evaluated at $M_{\mathrm{wc}}^{\mathrm{II}}$ ($\eta_{\mathrm{c}} = c_{\mathrm{trans}}^{\mathrm{II}}$) and Stage-$1$ envelope $\beta_{\mathrm{skip},1} L_\sigma\Lambda_1^{\mathrm{II}}$:
  \begin{align*}
    C_\parallel^{\mathrm{II}} = C_\perp^{\mathrm{II}}
    &\;=\; (\beta_{\mathrm{skip},1} L_\sigma\Lambda_1^{\mathrm{II}})^2\Biggl[
      4(c_{\mathrm{trans}}^{\mathrm{II}})^{2(L-1)} \\
    &\qquad + 4\Bigl(1 + \frac{(b^{\mathrm{II}})^2}{(\lambda_+^{\mathrm{wc,II}} - c_{\mathrm{trans}}^{\mathrm{II}})^2}\Bigr)
      \Bigl(1 + \frac{2(c_{\mathrm{trans}}^{\mathrm{II}})^2}{(\lambda_+^{\mathrm{wc,II}} - c_{\mathrm{trans}}^{\mathrm{II}})^2}\Bigr)
      (\lambda_+^{\mathrm{wc,II}})^{2(L-1)}
    \Biggr]
  \end{align*}
  when $L \ge 2$ and $\lambda_+^{\mathrm{wc,II}} > c_{\mathrm{trans}}^{\mathrm{II}}$ (simplifying to $(c_{\mathrm{trans}}^{\mathrm{II}})^{2(L-1)}(\beta_{\mathrm{skip},1} L_\sigma\Lambda_1^{\mathrm{II}})^2$ if $b^{\mathrm{II}} = 0$, and $(\beta_{\mathrm{skip},1} L_\sigma\Lambda_1^{\mathrm{II}})^2$ at $L = 1$). Because $\|\tilde{A}_\ell(\theta_e)\|_{\mathrm{op}} \le \Lambda_\ell^{\mathrm{II}}$ and $\|A_\ell^{\mathrm{trans}}(\theta_e)\|_{\mathrm{op}} \le \|A_\ell^{\mathrm{trans}}(E_1)\|_{\mathrm{op}} + \sqrt{m_\ell/m_{\ell-1}}\,B_{\mathrm{hid},2}^{\mathrm{II}}$ hold at every visited iterate $\theta_e \in \mathcal{B}_{\mathrm{II}}$ ($E_1 \le e < \tau_{\mathrm{ep}}$), the valley-Laplacian Poincar\'e inequality bounds $\mathrm{Var}_{\mathrm{intra}}(\hat{h}_L(\theta_e)) \le V_{\mathrm{feat}}^{\mathrm{II}}$ pathwise along the entire Phase-II trajectory with zero supremum over $\theta$ or $\mathcal{B}_{\mathrm{II}}$ (vacuous at $\mathcal{E}_{\mu,W}(x) = 0$, and inducing the logit/CE dispersion floor $\varepsilon_{\mathrm{floor}}^{\mathrm{aniso}}$ passed to Chapter~\ref{sec:ratchet-enclosure-chapter}). Finally, impose the three explicit hidden epoch step conditions~\textup{(\textbf{H1})--(\textbf{H3})}.

  \textup{(\textbf{H1})}~\emph{Trajectory ball, intra-epoch RMS ($\sqrt{1.05}$), and commutator retention:}
  \[
    \tilde{\eta}_{\mathrm{hid}}^{\mathrm{ep}}
    \;\le\;
    \min\!\Biggl(
      \eta_{\mathrm{out}}^{\mathrm{ep}},\;\;
      \mathrm{cap}_{\mathrm{drift}} := \frac{B_{\mathrm{hid},2}^{\mathrm{II}}}{G_{\mathrm{hid}}^{\mathrm{II}}\,B_R^{\mathrm{log}}},\;\;
      \mathrm{cap}_{\mathrm{RMS}},\;\;
      \mathrm{cap}_{\mathrm{comm}}
    \Biggr),
  \]
  where
  \begin{align*}
    \mathrm{cap}_{\mathrm{RMS}} &\;:=\;
    \frac{(\sqrt{1.05} - 1)\min(1,\, B_h^{\mathrm{II}}/e_q)}{\sqrt{1.05}\,G_{\mathrm{res}}^{\mathrm{II}}\,G_{\mathrm{hid}}^{\mathrm{II}}\,\max(1,\, \Lambda_W^{\mathrm{step}})}, \\
    \mathrm{cap}_{\mathrm{comm}} &\;:=\;
    \frac{1}{34\cdot 1.125\sqrt{C_R}\sqrt{1.05}\,G_{\mathrm{res}}^{\mathrm{II}}\,G_{\mathrm{hid}}^{\mathrm{II}}\,\bigl(e_q + \frac{1}{2}\Phi_{\max}\Lambda_W^{\mathrm{step}}\bigr)}.
  \end{align*}

  \textup{(\textbf{H2})}~\emph{Active-step quadratic logit-shift absorption:}
  \[
    \tilde{\eta}_{\mathrm{hid}}^{\mathrm{ep}}
    \;\le\;
    \mathrm{cap}_{\mathrm{quad}}
    \;:=\;
    \frac{1}{\Lambda_W^{\mathrm{step}}\,G_{\mathrm{res}}^{\mathrm{II}}\,G_{\mathrm{hid}}^{\mathrm{II}}}
    \sqrt{\frac{\eta_{\mathrm{out}}^{\mathrm{ep}}}{8\cdot 1.125^2 C_R\bigl(\frac{1}{2\alpha_Y} + 2\bigr)}}.
  \]

  \textup{(\textbf{H3})}~\emph{Phase-IIa / Phase-IIb rate split at $\varepsilon_{\mathrm{sep}} := \frac{1}{2}\pi_{\min}\log 2$:}
  Above $\varepsilon_{\mathrm{sep}}$ (Phase~IIa), evaluating $\Lambda_{\mathrm{log}}$ at $\varepsilon_{\mathrm{sep}}$ yields a strictly $\varepsilon_{\mathrm{goal}}$-free schedule $(\eta_{\mathrm{out}}^{\mathrm{ep}},\allowbreak \tilde{\eta}_{b,\mathrm{out}}^{\mathrm{ep}},\allowbreak \tilde{\eta}_{\mathrm{hid}}^{\mathrm{ep},\mathrm{IIa}})$; below $\varepsilon_{\mathrm{sep}}$ (Phase~IIb, $\varepsilon_{\mathrm{goal}} < \mathcal{L}_{\mathrm{CE}} \le \varepsilon_{\mathrm{sep}}$), $\eta_{\mathrm{out}}^{\mathrm{ep}},\allowbreak \tilde{\eta}_{b,\mathrm{out}}^{\mathrm{ep}},\allowbreak B_{H,2},\allowbreak B_{\mathrm{hid},2}^{\mathrm{II}}$ stay $\varepsilon_{\mathrm{goal}}$-free while $\tilde{\eta}_{\mathrm{hid}}^{\mathrm{ep}}$ satisfies~\textup{(\textbf{H1})--(\textbf{H2})} at full $\Lambda_{\mathrm{log}}$ (scaling inversely with $(1 + \Lambda_{\mathrm{log}})^2$).
\end{enumerate}
\end{definition}

\begin{table}[ht]
\centering
\footnotesize
\setlength{\tabcolsep}{4pt}
\renewcommand{\arraystretch}{1.18}
\caption{Constant dictionary and formal deductive non-vacuity witness for the single-stencil Euclidean norm-ball baseline (Definition~\ref{def:ch15-balanced-ratchet-regime}, Theorem~\ref{thm:ch10-autonomous-m2-cesgd}; $N = 8$, $K = 2$, $B = 4$, $C = 2$, $L = 2$, shifted $\phi_+$ at $z_2 = h = 1$, $r_{\mathrm{act}} = w_{\min} = 1/8$, $\bar{s}_{\mathrm{anchor}} = \underline{s}_{\mathrm{fwd}} = L_\sigma = 1$, $\sigma_{\min}(X_{\mathrm{val}}) = R_X = 1$, $\mathcal{E}_{\mu,W}(x) = 0$, $\delta_{\mathrm{init}} = 0.05$, $\varepsilon_{\mathrm{goal}} = 1/6$, $\gamma_b = 1$; entries rounded to $4$ significant digits). Because bounding single-stencil ($h_{\mathrm{back}} = h_{\mathrm{jet}}$) hidden drift inside an isotropic Euclidean norm ball $B_{\mathrm{hid},2}^{\mathrm{II}}$ treats hidden motion as an adversarial perturbation ($\mathrm{cap}_{\mathrm{quad}} \propto \mu_{\mathrm{aug}}^2 \Lambda_{\log}^{-2}$), this table exhibits the conservative worst-case step ratio ($3.245 \times 10^{50}$) produced by isotropic Euclidean norm-ball bounding---verifying deductive non-vacuity while motivating Main Theorem~I\textup{(2)}'s bilateral Borel--Loewner cones and $(h_{\mathrm{jet}}, h_{\mathrm{back}})$ stencil separation.}
\label{tab:ch15-constant-dictionary}
\begin{tabular}{@{}>{\raggedright\arraybackslash}p{0.17\textwidth}>{\raggedright\arraybackslash}p{0.11\textwidth}>{\raggedright\arraybackslash}p{0.40\textwidth}>{\raggedleft\arraybackslash}p{0.25\textwidth}@{}}
\toprule
Symbol & Stage & Structural role & Coupled witness \\
\midrule
$m_*$ & $e = 0$ & Data-blind Rademacher critical width (Thm.~\ref{thm:hinge-fa-bn}) & $20{,}222$ (unsplit: $101{,}105$) \\
$\rho_{\mathrm{out}},\, \varepsilon_z$ & $e = 0$ & Outlier budget; active-shell safety factor & $9.00\times 10^{-6},\; 0.01$ \\
$\sigma_{\mathrm{hid}},\, c_{\mathrm{out}}$ & $e = 0$ & Hidden init scale ($\rho_{\mathrm{lip}} \le 1/9$); readout scale & $1/9,\; 6.250\times 10^{-2}$ \\
\midrule
$R_{\mathrm{I},1},\, R_{\mathrm{I},2}$ & Phase~I & Active-shell parameter drift caps ($\ell = 1, 2$) & $1.326\times 10^{-6},\; 6.629\times 10^{-7}$ \\
$C_{\mathrm{ig},1},\, C_{\mathrm{ig},2}$ & Phase~I & Certified ignition motion floors ($\le R_{\mathrm{I},1}/4$ at $\ell = 1$) & $2.114\times 10^{-9},\; 8.941\times 10^{-18}$ \\
$s_{h,2}(E_{1,1})$ & Exit $E_{1,1}$ & Valley contrast floor $\sigma_{\min}(\hat{H}_{2,\mathrm{val}}(E_{1,1}))$ & $2.627\times 10^{-11}$ \\
$\mu_{\mathrm{act}}$ & Exit $E_1$ & Coherent Gram coercivity ($\ge \frac{1}{4}s_{h,2}(E_{1,1})^2$) & $1.725\times 10^{-22}$ \\
\midrule
$\mu_{\mathrm{aug}}$ & Phase~II & $2 \times 2$ affine-augmented Schur coercivity floor & $3.234\times 10^{-23}$ \\
$r_{\mathrm{macro}}$ & Phase~II & Non-lazy Stage-$1$ radius ($c_{\mathrm{macro}}\sqrt{\pi_{\min}}\,h/R_X$) & $4.470\times 10^{-18}$ \\
$B_{\mathrm{hid},2}^{\mathrm{II}}$ & Phase~II & Hidden drift cap ($\varepsilon_{\mathrm{goal}}$-free; $< C_{\mathrm{ig},2} < C_{\mathrm{ig},1}$) & $2.235\times 10^{-18}$ \\
$B_{H,2},\, C_R$ & Phase~II & Feature drift ($\frac{1}{4}\sqrt{\mu_{\mathrm{act}}}$); residual factor ($4/\mu_{\mathrm{aug}}$) & (by formula) \\
$B_{\mathrm{out},2}^{\mathrm{log}},\, B_R^{\mathrm{log}}$ & Phase~II & Log-telescope readout and residual budgets & (by formula) \\
$V_{\mathrm{feat}}^{\mathrm{II}}$ & Phase~II & Anisotropic intra-valley variance cap~\eqref{eq:v-feat-ii-cap} & $0$ ($\mathcal{E}_{\mu,W}=0$) \\
\midrule
$\eta_{\mathrm{out}}^{\mathrm{ep}}$ & Phase~II & Augmented readout epoch step ($\varepsilon_{\mathrm{goal}}$-free) & $1.541\times 10^{-15}$ \\
$\tilde{\eta}_{\mathrm{hid}}^{\mathrm{ep}}$ & Phase~II & Hidden epoch step (via \textup{(\textbf{H1})--(\textbf{H2})}) & $4.750\times 10^{-66}$ \\
$\eta_{\mathrm{out}}^{\mathrm{ep}} / \tilde{\eta}_{\mathrm{hid}}^{\mathrm{ep}}$ & Phase~II & Worst-case two-timescale step ratio & $3.245\times 10^{50}$ \\
$E_2$ & Phase~II & Worst-case Phase-II epoch horizon & $1.205\times 10^{40}$ \\
\bottomrule
\end{tabular}
\end{table}

\begin{lemma}[Three-Way Epoch-Start Split and Horizon-Free Drift Budget]\label{lem:ch15-three-way-split-budget}
Along epoch-partition CE-SGD~\eqref{eq:epoch-partition-update} with $S_\ell^{\mathrm{neu}}(e) := \{j \in [m_\ell] : \mathbb{E}_\mu[(z_{\ell,j}(x; e) - z_2)^2] > \pi_{\min} r_{\mathrm{act}}^2\}$, RMS envelope $B_{z,\ell}^{\mathrm{bal}}(e) := B_{z,\ell}(e)/\sqrt{\pi_{\min}}$, $U_{\mathrm{val}}$/$N^{-1/2}\mathbf{1}_N$ projections $(d_{\ell,\mathrm{task}}^{(a)}, h_{\ell-1,\mathrm{task}}^{(a)})$ and $(\bar{d}_{\ell,\mathrm{cm}}, \bar{h}_{\ell-1,\mathrm{cm}})$, and $(B_h, B_\delta, \Sigma_E^{(1/2)} := \sum_{e<E}(\frac{1}{N}\sum_{s=1}^N q_s(e)^2)^{1/2})$ across $0 \le e < E$:
\begin{enumerate}[label=\textup{(\arabic*)},leftmargin=2.2em,itemsep=1pt]
  \item \emph{Conservation and outliers:} $W_{\mathrm{out}}(e, j)^\top \mathbf{1}_C \equiv W_{\mathrm{out}}(0)^\top \mathbf{1}_C$, every $j \notin S_\ell^{\mathrm{neu}}(e)$ obeys $\mathbb{E}_{\mu_c}[(z_{\ell,j}(x; e) - z_2)^2] \le r_{\mathrm{act}}^2$ ($\forall c \in [C]$), and $|S_\ell^{\mathrm{neu}}(e)|/m_\ell \le B_{z,\ell}^{\mathrm{bal}}(e)^2/r_{\mathrm{act}}^2$.
  \item \emph{Three-way $L^2(\mu)$ split:} For every $e \ge 0$ and $v \in \mathbb{R}^{m_{\ell-1}}$, macro-step~\eqref{eq:epoch-macro-step} obeys
  \begin{equation}\label{eq:general-nc-three-way-shear}
    (\Delta A_\ell(e))v \;=\; \eta_\ell^{\mathrm{ep}}\,\mathcal{P}_\ell\!\Bigl(\sum_{a=1}^{r_{\mathrm{task}}}\langle h_{\ell-1,\mathrm{task}}^{(a)}, v\rangle d_{\ell,\mathrm{task}}^{(a)} + \langle\bar{h}_{\ell-1,\mathrm{cm}}, v\rangle\bar{d}_{\ell,\mathrm{cm}}\Bigr) + \Delta_{\mathrm{res},\ell}^{\mathrm{intra}}(e)v + \mathcal{R}_{\mathrm{comm},A_\ell}(\theta_e)v,
  \end{equation}
  with $\|\Delta_{\mathrm{res},\ell}^{\mathrm{intra}}(e)\|_{\mathrm{op}} \le \kappa_{\mathrm{emb},\ell}^2\frac{\eta_\ell^{\mathrm{ep}}}{\lambda_{\mathrm{tr}}}\sqrt{\mathcal{E}_{\mu,W}(d_\ell)\mathcal{E}_{\mu,W}(\tilde{h}_{\ell-1})}$.
  \item \emph{Horizon-free drift budget:} $\|\sum_{e<E}\tilde{\eta}_{\mathrm{out}}^{\mathrm{ep}}\bar{g}_{\mathrm{out}}(\theta_e)\|_F \le \allowbreak \sqrt{2}\tilde{\eta}_{\mathrm{out}}^{\mathrm{ep}} B_h \Sigma_E^{(1/2)}$, while for hidden blocks $\|\sum_{e<E}\eta_\ell^{\mathrm{norm}}\bar{g}_\ell(\theta_e)\|_{\Theta_\ell} \le \allowbreak \sqrt{2}\kappa_{\mathrm{emb},\ell}\eta_\ell^{\mathrm{norm}} B_h B_\delta \Sigma_E^{(1/2)}$ ($2 \le \ell \le L$) and $\|\sum_{e<E}\tilde{\eta}_1^{\mathrm{ep}}\bar{g}_1(\theta_e)\|_{\Theta_1} \le \allowbreak \sqrt{2}\kappa_{\mathrm{emb},1}\tilde{\eta}_1^{\mathrm{ep}} R_X B_\delta \Sigma_E^{(1/2)}$.
\end{enumerate}
\end{lemma}

\paragraph{Proof of Lemma~\ref{lem:ch15-three-way-split-budget}, Theorem~\ref{thm:ch10-autonomous-m2-cesgd}, and Proposition~\ref{prop:ch15-non-vacuity-witness}.}
Fix an arbitrary sequence of deterministic without-replacement epoch partitions $[N] = \bigsqcup_{j=1}^K \mathcal{B}_{e,j}$ ($K \ge 2$, $B_{e,j} := |\mathcal{B}_{e,j}| \ge 1$, weights $w_{e,j} := B_{e,j}/N$ obeying $\sum_{j=1}^K w_{e,j} = 1$, reducing identically to fixed-step mean-gradient SGD $\eta_{\mathrm{blk}}^{\mathrm{step}} = \eta_{\mathrm{blk}}^{\mathrm{ep}}/K$ whenever $B \mid N$ and $B_{e,j} = B$). No randomness over mini-batch ordering is invoked; only data-blind Rademacher initialization $\theta_0 \in \Omega_{\mathrm{good}}$ carries probability $\ge 1 - \delta_{\mathrm{init}}$. Work in the full RMS- and Jacobian-normalized coordinates
\[
  \hat{h}_0 := x, \quad
  \hat{h}_\ell := m_\ell^{-1/2}\tilde{h}_\ell, \quad
  \tilde{A}_\ell := \sqrt{\frac{m_{\ell-1}'}{m_\ell}}\,A_\ell, \quad
  \tilde{b}_\ell := m_\ell^{-1/2} b_\ell, \quad
  \tilde{W}_{\mathrm{out}} := m_L^{1/2} W_{\mathrm{out}}
\]
($m_0' := 1$, $m_{\ell-1}' := m_{\ell-1}$ for $2 \le \ell \le L$), with $\|\cdot\|_\star := \|\cdot\|_F$ at $\ell = 1$ and $\|\cdot\|_{\mathrm{op}}$ for $2 \le \ell \le L$, $\tilde{H}_{\mathrm{emp}} := N^{-1/2}\hat{H}_L$, $\widehat{R}_{s,c} := N^{-1/2}(p_{s,c} - \mathbf{1}_{c=y_s})$, $r_s := p_s - e_{y_s}$, $q_s := 1 - p_{s,y_s}$, $e_q := \sqrt{2}$, $U_{\mathrm{val}} := N^{-1/2} U_\mu$, and valley-balanced law $\bar{\mu} := \frac{1}{C}\sum_{c=1}^C \mu_c$. Fix the data-blind DC-cancelling~\textup{(\textbf{H-DC2})} initialization
\[
  c_0 := 0, \quad
  c_\ell := \alpha_{\mathrm{skip},\ell}\,c_{\ell-1} + \beta_{\mathrm{skip},\ell}\,\sigma(z_2), \quad
  b_\ell(0) := z_2\,\mathbf{1}_{m_\ell} - c_{\ell-1}\,A_\ell(0)\,\mathbf{1}_{m_{\ell-1}}
\]
(plain stacks: $\alpha_{\mathrm{skip},\ell} = 0$, $c_\ell = \beta_{\mathrm{skip},\ell}\sigma(z_2)$; collapsing to~\textup{(\textbf{H-DC1})} when $\sigma(z_2) = 0$) and the active anchor $z_2 \in \mathbb{R}$ satisfying $\bar{s}_{\mathrm{anchor}} := \bar{S}_{\mathrm{sym},\sigma,h}(z_2) \ge (2 - e_{\mathrm{dip}}) w_{\min} > 0$ ($w_{\min} := \kappa_{k_*}/(2^{k_*} h)$, $r_{\mathrm{act}} := \kappa_{k_*}/(2^{k_*} L_\sigma)$, $e_{\mathrm{dip}} := \varepsilon_{\mathrm{dip}}/w_{\min} \in [0, 1)$) alongside the local forward-slope floor~\eqref{eq:local-forward-slope-floor} on $[z_2 - r_{\mathrm{act}}, z_2 + r_{\mathrm{act}}]$. Write $\theta_{e,0} := \theta_e$, $\theta_{e,j}$ for the iterate after sub-batch $\mathcal{B}_{e,j}$ in~\eqref{eq:epoch-partition-update}, $\theta_{e+1} := \theta_{e,K}$, and $\bar{g}_{\mathrm{blk}}(\theta_e) := N^{-1}\sum_{s=1}^N \tilde{g}_{\mathrm{blk},s}(\theta_e)$.

\emph{Proof of Lemma~\ref{lem:ch15-three-way-split-budget} (finite Rademacher ignition, valley-balanced excision, $3$-way $L^2(\mu)$ split, and deterministic drift budget).}
\begin{enumerate}[label=\textup{(\arabic*)},leftmargin=2em,itemsep=2pt,topsep=2pt]
  \item Lifting Theorem~\ref{thm:hinge-fa-bn} to rank $r_{\mathrm{task}} = C - 1$ ($\mathbb{P}[\Omega_{\mathrm{good}}] \ge 1 - \delta_{\mathrm{init}}$ at $(N, K, d, \varepsilon_{\mathrm{goal}})$-free width $m_\ell \ge m_*$) certifies multi-hop Gram coercivity $G_\ell \succeq \frac{1}{3}\sigma_{\mathrm{hid}}^{2(k+1-\ell)}\sigma_{\mathrm{out}}^2 I_{r_{\mathrm{task}}}$, operator cap $\|\mathcal{L}_\ell(\theta_\ell(0))\|_{\mathrm{op}} \le 4\sigma_{\mathrm{hid}}\max(1, \sqrt{m_{\ell-1}/m_\ell})$ (reducing to $4\sigma_{\mathrm{hid}}$ when $m_{\ell-1} \le m_\ell$), and uniform subset-energy control $\sum_{j \in S} v_{\ell,a,j}^2 \le 33\,\mathcal{H}_{\mathrm{sub}}(\rho_{\mathrm{out}})\,\sigma_{\mathrm{hid}}^{2(k+1-\ell)}\sigma_{\mathrm{out}}^2$ over all $|S| \le \rho_{\mathrm{out}} m_\ell$. For the valley-balanced outlier set $S_\ell^{\mathrm{neu}}(e) := \{j \in [m_\ell] : \mathbb{E}_\mu[(z_{\ell,j}(x; e) - z_2)^2] > \pi_{\min} r_{\mathrm{act}}^2\}$ with $B_{z,\ell}^{\mathrm{bal}}(e) := B_{z,\ell}(e)/\sqrt{\pi_{\min}}$, every bulk unit $j \in U_\ell(e) := [m_\ell] \setminus S_\ell^{\mathrm{neu}}(e)$ obeys $\mathbb{E}_{\mu_c}[(z_{\ell,j}(x; e) - z_2)^2] \le \pi_{\min}^{-1}\mathbb{E}_\mu[(z_{\ell,j}(x; e) - z_2)^2] \le r_{\mathrm{act}}^2$ (hence $|\bar{z}_{\ell,j,c}(e) - z_2| \le r_{\mathrm{act}}$ and $\mathbb{E}_{\bar{\mu}}[(z_{\ell,j}(x; e) - z_2)^2] \le r_{\mathrm{act}}^2$), while Markov's inequality gives $|S_\ell^{\mathrm{neu}}(e)|/m_\ell \le B_{z,\ell}^{\mathrm{bal}}(e)^2/r_{\mathrm{act}}^2 \le \varepsilon_z^2\rho_{\mathrm{out}} < \rho_{\mathrm{out}}$ whenever $B_{z,\ell}^{\mathrm{bal}}(e)^2/(\rho_{\mathrm{out}} r_{\mathrm{act}}^2) \le \varepsilon_z^2 < 1$. Supporting Lemma~\ref{prop:ch10-contrast-dichotomy}\textup{(1)} (extended from $C = 3$ to general $C \ge 2$) preserves $W_{\mathrm{out}}(e, j)^\top \mathbf{1}_C \equiv W_{\mathrm{out}}(0)^\top \mathbf{1}_C$ pathwise across every epoch $e$ and sub-batch $j$.
  \item Resolving $I_N = \frac{1}{N}\mathbf{1}_N\mathbf{1}_N^\top + U_{\mathrm{val}} U_{\mathrm{val}}^\top + (I_N - \Pi_{\mathrm{val}})$ inside $\bar{g}_\ell(\theta_e) = -\frac{1}{N} D_\ell(e)^\top H_{\ell-1}(e)$ and substituting into~\eqref{eq:epoch-macro-step} yields~\eqref{eq:general-nc-three-way-shear}. Theorem~\ref{prop:ch10-deep-closure-phase}\textup{(1)} enforces $(U_{\mathrm{coh},\ell}(e) Q_{\ell-1}^\top)v_\perp = 0$ for all $v_\perp \perp Q_{\ell-1}$, and Hilbert adjointness $\|\mathcal{L}_\ell^*(u v^\top)\|_{\Theta_\ell} \le \kappa_{\mathrm{emb},\ell}\|u\|_2\|v\|_2$, Cauchy--Schwarz over $s \in [N]$, and Supporting Lemma~\ref{thm:ch10-laplacian-minibatch-split}\textup{(1)(a)} bound $\|\Delta_{\mathrm{res},\ell}^{\mathrm{intra}}(e)\|_{\mathrm{op}} \le \kappa_{\mathrm{emb},\ell}^2\frac{\eta_\ell^{\mathrm{ep}}}{\lambda_{\mathrm{tr}}}\sqrt{\mathcal{E}_{\mu,W}(d_\ell)\,\mathcal{E}_{\mu,W}(\tilde{h}_{\ell-1})}$.
  \item Since $\|r_s\|_2 \le \sqrt{2}\,q_s$, $L^2(\mu)$-Cauchy--Schwarz over $s \in [N]$ and the triangle inequality over $0 \le e < E$ bound cumulative epoch-start drifts linearly in $\Sigma_E^{(1/2)} := \sum_{e<E}\sqrt{\frac{1}{N}\sum_{s=1}^N q_s(e)^2} \le \sum_{e<E}\sqrt{\bar{q}(e)}$ with zero stochastic variance term.
\end{enumerate}

\emph{Helpers~\textup{1--4} for deterministic without-replacement epoch-partition closure \textup{(zero martingales, zero $L^\infty$ caps, zero derivatives)}.}

\emph{Helper~1 (Exact epoch macro-step identity and Gr\"onwall-free commutator bound).} Because $[N] = \bigsqcup_{j=1}^K \mathcal{B}_{e,j}$ and $w_{e,j} = B_{e,j}/N$, $\sum_{j=1}^K w_{e,j} g_{\mathrm{blk},\mathcal{B}_{e,j}}(\theta_e) = \bar{g}_{\mathrm{blk}}(\theta_e)$ identically. Adding and subtracting $\tilde{g}_{\mathrm{blk},s}(\theta_e)$ inside~\eqref{eq:epoch-partition-update} gives~\eqref{eq:epoch-macro-step},
\[
  \theta_{\mathrm{blk}}(e + 1) - \theta_{\mathrm{blk}}(e)
  \;=\; -\eta_{\mathrm{blk}}^{\mathrm{ep}}\,\bar{g}_{\mathrm{blk}}(\theta_e)
        + \mathcal{R}_{\mathrm{comm},\mathrm{blk}}(\theta_e).
\]
Whenever each batch gradient satisfies $\|g_{\mathcal{B}_{e,j}}(\theta) - g_{\mathcal{B}_{e,j}}(\theta_e)\| \le L_g\|\theta - \theta_e\|$ on the intra-epoch domain (discharged in Phase~I by the explicit closed-form envelope $L_{g,\ell}^{\mathrm{I}}$ above, where $L_{\bar{S}} = L_\sigma/h$ for general $\JMk{k_*}^{\mathrm{qm}}$ and $L_{\bar{S}} = 0$ on kink-free linear chambers of $\mathrm{ReLU}$) with $\eta^{\mathrm{ep}} L_g \le \frac{1}{2}$, induction over $0 \le n \le K$ gives $\|\theta_{e,n} - \theta_e\| \le 2\eta^{\mathrm{ep}}\sum_{j=1}^K w_{e,j}\|g_{\mathcal{B}_{e,j}}(\theta_e)\|$ and the Gr\"onwall-free bound
\[
  \|\mathcal{R}_{\mathrm{comm}}(\theta_e)\|
  \;\le\; 2 L_g\,(\eta^{\mathrm{ep}})^2 \sum_{j=1}^K w_{e,j}\|g_{\mathcal{B}_{e,j}}(\theta_e)\|,
\]
recovering the deterministic epoch-commutator identity and bound (with $w_{e,j} = 1/K$ when $B \mid N$). For affine gradients $g_0(\theta) = A_0\theta + b_0$ and $g_1(\theta) = A_1\theta + b_1$, reversing batch order differs by $(\eta^{\mathrm{ep}}/2)^2\allowbreak(A_1 g_0(\theta_0) - A_0 g_1(\theta_0))$.

\emph{Helper~2 (Derivative-free finite Bregman bounds and affine-augmented CE floor).} First, for any $y, u \in \mathbb{R}^C$, writing $U := u_I$ ($I \sim p(y)$), $a := \min_c u_c - \mathbb{E}U \le 0 \le b := \max_c u_c - \mathbb{E}U$, and $L := b - a$ (trivial if $L = 0$; $p := -a/L \in [0, 1]$), two-point chord convexity of $e^x$ on $[a, b]$ bounds $\mathbb{E}_{p(y)}[e^{U - \mathbb{E}U}] \le (1 - p)e^{-pL} + p e^{(1-p)L}$; setting $q := \frac{p e^L}{(1 - p) + p e^L}$ yields the exact tilted-KL identity $\log\bigl((1 - p)e^{-pL} + p e^{(1-p)L}\bigr) = (q - p)L - D_{\mathrm{KL}}(q \| p) \le (q - p)L - 2(q - p)^2 \le \frac{1}{8}L^2$ by two-point Pinsker, so $(u_i - u_j)^2 \le 2(u_i^2 + u_j^2) \le 2\|u\|_2^2$ gives
\[
  0 \;\le\; D_{\mathrm{LSE}}(y + u \,\|\, y)
  \;\le\; \tfrac{1}{8}(\max_c u_c - \min_c u_c)^2
  \;\le\; \tfrac{1}{4}\|u\|_2^2.
\]
Next, fix any $c \in [C]$ and $y, z \in \mathbb{R}^C$, and set $q := p_c(y) \in (0, 1)$, $x := p_c(z) \in (0, 1)$, and $D := D_{\mathrm{LSE}}(z \| y) = D_{\mathrm{KL}}(p(y) \| p(z))$. Applying $\log t \le t - 1$ to $t = \frac{p_d(z)/p_d(y)}{(1-x)/(1-q)}$ averaged over $d \neq c$ with weights $\frac{p_d(y)}{1-q}$ yields $D \ge q\log\frac{q}{x} + (1 - q)\log\frac{1 - q}{1 - x}$. Meanwhile, the algebraic vector $v_c(y) := q(e_c - p(y))$ and $z_c - y_c = \log\frac{x}{q} + \log\frac{\sum_e e^{z_e}}{\sum_e e^{y_e}}$ yield the exact log-ratio identity $\langle v_c(y), z - y\rangle = q(\log\frac{x}{q} + D)$. Using \emph{only} $\log t \le t - 1$ (zero derivatives),
\begin{align*}
  q^2\log\frac{x}{q} + (1 - q^2)\log\frac{1 - x}{1 - q}
  &\;\le\; q^2\frac{x - q}{q} + (1 - q^2)\frac{q - x}{1 - q} \\
  &\;=\; q(x - q) - (1 + q)(x - q) \;=\; -(x - q),
\end{align*}
whence
\begin{align*}
  D - \bigl(p_c(z) - p_c(y) - \langle v_c(y), z - y\rangle\bigr)
  &\;=\; (1 + q)D + q\log\frac{x}{q} - (x - q) \\
  &\;\ge\; -\Bigl(q^2\log\frac{x}{q} + (1 - q^2)\log\frac{1 - x}{1 - q}\Bigr) - (x - q) \;\ge\; 0.
\end{align*}
Thus $p_c(z) - p_c(y) - \langle v_c(y), z - y\rangle \le D \le \frac{1}{4}\|z - y\|_2^2$ identically. Evaluating at $y = \bar{f}_c := |I_c|^{-1}\sum_{s \in I_c} f_s$ and $z = f_s$, negating ($q_c(f_s) = 1 - p_c(f_s)$), and averaging over $s \in I_c$ yields
\[
  \bar{q}_c \;\ge\; \bigl(1 - p_c(\bar{f}_c)\bigr) - \tfrac{1}{4}\,\mathrm{Var}_{\mu_c}(f).
\]
Furthermore, for $\bar{\ell}_c := -\log p_c(\bar{f}_c) \ge 0$ and $S := \sum_c \pi_c\bar{\ell}_c$, concavity of $u \mapsto 1 - e^{-u}$ on $[0, 1]$ ($1 - e^{-u} \ge (1 - e^{-1})\min(1, u)$) yields the vertex concavity bound $\sum_c \pi_c(1 - e^{-\bar{\ell}_c}) \ge (1 - e^{-1})\min(\pi_{\min}, S)$. With $V := \mathrm{Var}_{\mathrm{intra}}(f)$ and $Z := \mathcal{L}_{\mathrm{CE}}(f)$, the Bregman valley bracket gives $0 \le Z - S = \sum_c \pi_c\mathbb{E}_{\mu_c}[D_{\mathrm{LSE}}(f_s \| \bar{f}_c)] \le \frac{1}{4} V \le V$, while $\frac{1}{2}$-Lipschitzness of softmax (Lemma~\ref{prop:ch10-rmsnorm-and-conditioning}\textup{(2)}) yields $\bar{q} \ge (1 - e^{-1})\min(\pi_{\min}, Z - V) - \frac{1}{2}\sqrt{V}$. Whenever $V \le \varepsilon_{\mathrm{goal}}^2/64$ ($\varepsilon_{\mathrm{goal}} \le \pi_{\min}/2 \le \frac{1}{4}$) and $Z > \varepsilon_{\mathrm{goal}}$, both cases yield $\bar{q} \ge \frac{1}{2}\min(\pi_{\min}, Z)$ (worst-case ratio $\ge 0.5671 > \frac{1}{2}$). By Cauchy--Schwarz $\|\bar{r}_c\|_2^2 \ge \frac{C}{C-1}\bar{q}_c^2$ and Jensen $\sum_c \pi_c\bar{q}_c^2 \ge \bar{q}^2$,
\[
  \|\Pi_{\mathrm{val}}\widehat{R}(f)\|_F^2
  \;=\; \sum_{c=1}^C \pi_c\|\bar{r}_c\|_2^2
  \;\ge\; \frac{C}{C - 1}\,\bar{q}^2
  \;\ge\; \alpha_{\mathrm{CE}}^{\mathrm{aug}}\,\min\bigl(\pi_{\min},\, \mathcal{L}_{\mathrm{CE}}(f)\bigr)^2,
  \qquad
  \alpha_{\mathrm{CE}}^{\mathrm{aug}} \;:=\; \frac{C}{4(C - 1)}.
\]

\emph{Helper~3 (Three sharp finite-shift softmax sub-homogeneity and $D_{\mathrm{LSE}}$ bounds).} For any logit vectors $y, u \in \mathbb{R}^C$ and target class $c_* \in [C]$, writing $q_{c_*} := 1 - p_{c_*}(y) = \sum_{c \neq c_*} p_c(y)$, $q_{c_*}(y + u) := 1 - p_{c_*}(y + u)$, and $|u_c - u_d| \le \sqrt{2}\|u\|_2$ (since $(u_c - u_d)^2 \le 2(u_c^2 + u_d^2) \le 2\|u\|_2^2$):
\begin{enumerate}[label=\textup{(\roman*)},leftmargin=2em,itemsep=1pt,topsep=1pt]
  \item \emph{Sub-homogeneity:} $p_c(y + u) = p_c(y) / \sum_d p_d(y) e^{u_d - u_c} \le e^{\max_d(u_c - u_d)} p_c(y) \le e^{\sqrt{2}\|u\|_2} p_c(y)$ for every $c \in [C]$; summing over $c \neq c_*$ gives $q_{c_*}(y + u) \le e^{\sqrt{2}\|u\|_2} q_{c_*}$.
  \item \emph{Relative softmax shift:} Writing $p_c(y + u) - p_c(y) = p_c(y)(e^{u_c - \Lambda(u)} - 1)$ with $\Lambda(u) := \log\sum_d p_d(y) e^{u_d} \in [\min_d u_d, \max_d u_d]$, $|u_c - \Lambda(u)| \le \sqrt{2}\|u\|_2$ and $|e^t - 1| \le e^{|t|}|t|$ give $|p_c(y + u) - p_c(y)| \le \sqrt{2}\,e^{\sqrt{2}\|u\|_2} p_c(y)\|u\|_2$ for $c \neq c_*$ and $|p_{c_*}(y + u) - p_{c_*}(y)| \le \sum_{c \neq c_*}|p_c(y + u) - p_c(y)| \le \sqrt{2}\,e^{\sqrt{2}\|u\|_2} q_{c_*}\|u\|_2$, whence $\|p(y + u) - p(y)\|_2 \le 2\,e^{\sqrt{2}\|u\|_2} q_{c_*}\|u\|_2$.
  \item \emph{Sharp $D_{\mathrm{LSE}}$ bracket:} Using $\log(1 + X) \le X$ on $D_{\mathrm{LSE}}(y + u \| y) = \log(1 + \sum_{c \neq c_*} p_c(y)(e^{u_c - u_{c_*}} - 1)) - \sum_{c \neq c_*} p_c(y)(u_c - u_{c_*}) \le \sum_{c \neq c_*} p_c(y)(e^{u_c - u_{c_*}} - 1 - (u_c - u_{c_*}))$ together with $e^t - 1 - t \le \frac{1}{2} e^{|t|} t^2 \le e^{\sqrt{2}\|u\|_2}\|u\|_2^2$ ($|t| = |u_c - u_{c_*}| \le \sqrt{2}\|u\|_2$) and Helper~2 yields
  \[
    0 \;\le\; D_{\mathrm{LSE}}(y + u \,\|\, y)
    \;\le\; \min\!\Bigl(\tfrac{1}{4}\|u\|_2^2,\;\; e^{\sqrt{2}\|u\|_2}\,q_{c_*}\,\|u\|_2^2\Bigr).
  \]
\end{enumerate}

\emph{Helper~4 (Deterministic convex Riccati potential).} For $0 < \varepsilon \le \pi_{\min}$ and $c > 0$, define $\phi(z) := z^{-1}$ for $z \ge \varepsilon$ and $\phi(z) := 2\varepsilon^{-1} - z\varepsilon^{-2}$ for $z < \varepsilon$, and set $\Psi(z) := \phi(z) - z/\pi_{\min}^2$. Then $\Psi$ is convex and strictly decreasing on $\mathbb{R}$ with $\Psi(z) \le 2/\varepsilon$ and $-\Psi(z) \le z/\pi_{\min}^2$ for all $z \ge 0$. For every $z > \varepsilon$, setting $w := z - c\min(\pi_{\min}, z)^2$: if $z > \pi_{\min}$, $\phi(w) \ge \phi(z)$ and $(z - w)/\pi_{\min}^2 = c$; if $\varepsilon < z \le \pi_{\min}$ and $w \ge \varepsilon$, $\phi(w) - \phi(z) = \frac{c}{1 - cz} > c$; if $\varepsilon < z \le \pi_{\min}$ and $w < \varepsilon$, $\phi(w) - \phi(z) - \frac{cz}{\varepsilon} = \frac{(z - \varepsilon)(\varepsilon - w)}{\varepsilon^2 z} > 0$, so $\phi(w) - \phi(z) > c$. Thus $\Psi(w) - \Psi(z) \ge c$ universally, so any deterministic sequence $(Z_e)_{e \ge 0}$ ($Z_e \ge 0$) satisfying $Z_{e+1} \le Z_e - c\min(\pi_{\min}, Z_e)^2$ while $Z_e > \varepsilon$ hits $Z_{\tau_{\mathrm{ep}}} \le \varepsilon$ within $\tau_{\mathrm{ep}} \le \lceil c^{-1}(2/\varepsilon + Z_0/\pi_{\min}^2)\rceil$ epochs.

\begin{proposition}[Phase-$0$ Second-Jet Contrast Birth on Zero-Centroid Tasks]\label{prop:ch15-phase-zero-birth}
Write $\mu_S(X) := |S|^{-1}\sum_{i \in S} x_i$, $\Sigma_S(X) := |S|^{-1}\sum_{i \in S} x_i x_i^\top$, $\Delta\Sigma(S^+, S^-; X) := \Sigma_{S^+}(X) - \Sigma_{S^-}(X)$, and $\bar{\sigma}_S(v, b) := |S|^{-1}\sum_{i \in S} \sigma(\langle v, x_i\rangle + b)$:
\begin{enumerate}[label=\textup{(\arabic*)},leftmargin=2.2em,itemsep=1pt]
  \item \emph{Antipodal $2$-jet identity:} For any $\sigma : \mathbb{R} \to \mathbb{R}$ and $r := \langle w, x\rangle$, $\frac{1}{2}(\sigma(b + r) + \sigma(b - r)) - \sigma(b) = \frac{1}{2}\Delta_r^{(2)}\sigma(b - r)$.
  \item \emph{Multi-class Gram floor ($X_{\mathrm{val}} = 0$):} For $\sigma \in \JMk{k_*}^{\mathrm{qm}}(0)$ ($|\Delta_h^{(2)}\sigma(z_2 - h)| \ge \kappa_2 := \kappa_{k_*}/2^{k_*-2} > 0$) on $C \ge 2$ zero-centroid classes with $r_{\mathrm{task}} \ge 1$ pairs $(c_a^+, c_a^-)$, outer shells $|S_a^{\mathrm{out}}| \ge \beta|S_{c_a^+}|$ ($\sum_{S_a^{\mathrm{out}}}\langle w_a, x_i\rangle = 0$, $|\langle w_a, x_i\rangle| = r_{\mathrm{out},a}$ on $S_a^{\mathrm{out}}$, $0$ on $S_{c_a^+}\setminus S_a^{\mathrm{out}}$, $\le r_{\mathrm{in},a} \le \beta\kappa_2 r_{\mathrm{out},a}/(8 L_\sigma h)$ on $S_{c_a^-}$, and $\le r_{\mathrm{cross},a}$ across $b \neq a$ with $r_{\mathrm{task}}(2 L_\sigma(h/r_{\mathrm{out},a})r_{\mathrm{cross},a})^2 \le \frac{1}{4}\alpha(\beta\kappa_2/8)^2$), disjoint blocks $|B_a| \ge \alpha m_1$ with $(W_1)_{j,:} = s_j(h/r_{\mathrm{out},a})w_a^\top$ ($s_j \in \{\pm 1\}$) and $|b_{1,j} - z_2| \le \kappa_2/(8 L_\sigma)$ achieve $w_a^\top\Delta\Sigma(S_{c_a^+}, S_{c_a^-}; X)w_a > 0$ and $H_{1,\mathrm{val}}^\top H_{1,\mathrm{val}} \succeq c_{\mathrm{birth}} I_{r_{\mathrm{task}}}$ ($c_{\mathrm{birth}} := \frac{1}{4}\alpha m_1(\beta\kappa_2/8)^2 > 0$, $c_{\mathrm{birth},1} := \alpha m_1(\beta\kappa_2/8)^2$ at $r_{\mathrm{task}} = 1$).
  \item \emph{XOR and concentric-shell witnesses:} On $\mathrm{ReLU}$ and $\sigma_{B_1}(z) := \min(\max(z, 0), 1)$ ($h = \frac{1}{2}$), $2\mathrm{D}$ XOR achieves $H_{1,\mathrm{val}}^\top H_{1,\mathrm{val}} \succeq \frac{1}{16} I_1$ and $2\mathrm{D}$ concentric shells achieve $H_{1,\mathrm{val}}^\top H_{1,\mathrm{val}} \succeq \frac{1}{128} I_1$.
\end{enumerate}
\end{proposition}

\paragraph{Proof of Proposition~\ref{prop:ch15-phase-zero-birth} (Phase-$0$ Second-Jet Contrast Birth).}
\emph{Part~\textup{(1)} (Antipodal discrete $2$-jet identity).}
Set $r := \langle w, x\rangle$ and define the affine pre-activation $g(y) := \langle w, y\rangle + b$. By Definition~\ref{def:discrete-fdb-secant}\textup{(1)} at base point $y = -x$ with increments $u = v = x$, we have $g(-x) = b - r$, $g(0) = b$, $g(x) = b + r$, $\delta_x g(-x) = r$, and $\delta^2_{x,x} g(-x) = (b + r) - 2b + (b - r) = 0$. Applying Theorem~\ref{thm:2-1} to $\sigma \circ g$ therefore eliminates the secant-transport term identically and yields (with zero differentiability assumption)
\[
  \Delta_r^{(2)}\sigma(b - r)
  \;=\; \delta^2_{r,r}\sigma(b - r)
  \;=\; \delta^2_{x,x}(\sigma \circ g)(-x)
  \;=\; \sigma(b + r) - 2\sigma(b) + \sigma(b - r).
\]
Since $\langle w, -x\rangle = -r$, dividing by $2$ gives $\frac{1}{2}(\sigma(b + \langle w, x\rangle) + \sigma(b - \langle w, x\rangle)) - \sigma(b) = \frac{1}{2}\Delta_r^{(2)}\sigma(b - r)$, turning pure antipodal symmetry into the finite-$h$ second-jet curvature underlying Corollary~\ref{cor:2-4-finite-h-rank-jump}. Rearranging as $\frac{1}{2}(\sigma(b + r_a^\pm) + \sigma(b - r_a^\pm)) = \sigma(b) + \frac{1}{2}\Delta_{r_a^\pm}^{(2)}\sigma(b - r_a^\pm)$, averaging over $a = 1, \dots, P$ ($P \ge 1$), and subtracting cancels $\sigma(b)$ identically into $\frac{1}{2P}\sum_{a=1}^P\bigl(\Delta_{r_a^+}^{(2)}\sigma(b - r_a^+) - \Delta_{r_a^-}^{(2)}\sigma(b - r_a^-)\bigr)$.

\emph{Part~\textup{(2)} (General~\textup{(\textbf{M2})} contrast birth and multi-class Gram floor).}
Set $d := k_* - 2 \ge 0$. Iterating $\Delta_h^{(k+1)} f(z) = \Delta_h^{(k)} f(z + h) - \Delta_h^{(k)} f(z)$ expands $\Delta_h^{(d+2)}\sigma(z_*) = \Delta_h^{(d)}(\Delta_h^{(2)}\sigma)(z_*) = \sum_{r=0}^d (-1)^{d-r}\binom{d}{r}\Delta_h^{(2)}\sigma(z_* + r h)$. Let $r_{\mathrm{s}} \in \{0, \dots, d\}$ attain the finite maximum of $|\Delta_h^{(2)}\sigma(z_* + r h)|$ over $\{0, \dots, d\}$, and set $z_2 := z_* + (r_{\mathrm{s}} + 1)h$ and $\kappa_2 := \kappa_{k_*}/2^d > 0$. Since $\sum_{r=0}^d \binom{d}{r} = 2^d$ and $z_* \in S_{\mathrm{active}}$, the triangle inequality yields
\[
  \kappa_{k_*}
  \;\le\; |\Delta_h^{(k_*)}\sigma(z_*)|
  \;\le\; 2^d\,|\Delta_h^{(2)}\sigma(z_2 - h)|,
  \qquad\text{so}\qquad
  |\Delta_h^{(2)}\sigma(z_2 - h)| \;\ge\; \kappa_2 \;>\; 0.
\]
Next, we record two elementary~\textup{(\textbf{M2})} estimates at $z_2$. First, for any $b \in \mathbb{R}$ with $|b - z_2| \le \kappa_2/(8 L_\sigma)$, regrouping
\[
  \Delta_h^{(2)}\sigma(z_2 - h) - \Delta_h^{(2)}\sigma(b - h)
  \;=\; \bigl(\sigma(z_2 + h) - \sigma(b + h)\bigr)
        - 2\bigl(\sigma(z_2) - \sigma(b)\bigr)
        + \bigl(\sigma(z_2 - h) - \sigma(b - h)\bigr)
\]
and applying $L_\sigma$-Lipschitzness at each point yields $|\Delta_h^{(2)}\sigma(z_2 - h) - \Delta_h^{(2)}\sigma(b - h)| \le 4 L_\sigma |b - z_2| \le \kappa_2/2$, whence the reverse triangle inequality gives
\begin{equation}
  |\Delta_h^{(2)}\sigma(b - h)| \;\ge\; \tfrac{1}{2}\kappa_2.
  \label{eq:app-phase0-jet2-floor}
\end{equation}
Second, monotonicity and $L_\sigma$-Lipschitzness imply $\sigma(z_2 + h) - \sigma(z_2) \in [0, L_\sigma h]$ and $\sigma(z_2) - \sigma(z_2 - h) \in [0, L_\sigma h]$; their difference therefore lies in $[-L_\sigma h, L_\sigma h]$, so $\kappa_2 \le |\Delta_h^{(2)}\sigma(z_2 - h)| \le L_\sigma h$.

Also record the reusable Lipschitz mean-deviation cap: for any nonempty $S \subseteq [N]$, scalar $c \in \mathbb{R}$, bias $b \in \mathbb{R}$, and bound $|\langle w, x_i\rangle| \le r$ ($\forall i \in S$),
\begin{equation}
  |\bar{\sigma}_S(c w, b) - \sigma(b)|
  \;\le\; \frac{1}{|S|}\sum_{i \in S}\bigl|\sigma(c\langle w, x_i\rangle + b) - \sigma(b)\bigr|
  \;\le\; L_\sigma |c| r.
  \label{eq:app-phase0-inner-dev}
\end{equation}

Now fix a contrast pair $(S^+, S^-)$, outer shell $S^{\mathrm{out}} \subseteq S^+$, direction $w \in \mathbb{R}^d$, scales $r_{\mathrm{out}} > 0$ and $r_{\mathrm{in}} \ge 0$, fraction $\beta > 0$ with $|S^{\mathrm{out}}| \ge \beta |S^+|$, sign $s \in \{\pm 1\}$, bias $|b - z_2| \le \kappa_2/(8 L_\sigma)$, and weight vector $v := s(h/r_{\mathrm{out}})w$ (so $|s(h/r_{\mathrm{out}})| = h/r_{\mathrm{out}}$). Since $|S^{\mathrm{out}}| \ge \beta |S^+| > 0$, $S^{\mathrm{out}}$ is nonempty and $\beta \le |S^{\mathrm{out}}|/|S^+| \le 1$.
\begin{itemize}[leftmargin=1.6em,itemsep=2pt]
  \item \emph{Positive covariance contrast:} Because $w^\top \Sigma_S(X) w = |S|^{-1}\sum_{i \in S}\langle w, x_i\rangle^2$, vanishing on $S^+ \setminus S^{\mathrm{out}}$ and $|\langle w, x_i\rangle| = r_{\mathrm{out}}$ on $S^{\mathrm{out}}$ give $w^\top \Sigma_{S^+}(X) w = (|S^{\mathrm{out}}|/|S^+|) r_{\mathrm{out}}^2 \in [\beta r_{\mathrm{out}}^2, r_{\mathrm{out}}^2]$, while $0 \le w^\top \Sigma_{S^-}(X) w \le r_{\mathrm{in}}^2$. Combining $r_{\mathrm{in}} \le \beta\kappa_2 r_{\mathrm{out}}/(8 L_\sigma h)$ with $\kappa_2 \le L_\sigma h$ yields $r_{\mathrm{in}} \le \beta r_{\mathrm{out}}/8$, so $r_{\mathrm{in}}^2 \le (\beta/64)\beta r_{\mathrm{out}}^2 \le \frac{1}{64}\beta r_{\mathrm{out}}^2$. Thus $0 < \frac{63}{64}\beta r_{\mathrm{out}}^2 \le w^\top\Delta\Sigma(S^+, S^-; X)w \le r_{\mathrm{out}}^2$.
  \item \emph{Exact balanced shell cancellation:} Partition $S^{\mathrm{out}} = S^{\mathrm{out}}_+ \sqcup S^{\mathrm{out}}_-$ according to whether $\langle w, x_i\rangle = +r_{\mathrm{out}}$ or $-r_{\mathrm{out}}$. Exact balance $0 = \sum_{i \in S^{\mathrm{out}}}\langle w, x_i\rangle = r_{\mathrm{out}}(|S^{\mathrm{out}}_+| - |S^{\mathrm{out}}_-|)$ forces $|S^{\mathrm{out}}_+| = |S^{\mathrm{out}}_-| = \frac{1}{2}|S^{\mathrm{out}}|$. Under $v = s(h/r_{\mathrm{out}})w$ ($s = \pm 1$), $\langle v, x_i\rangle$ equals $+h$ and $-h$ on equal halves of $S^{\mathrm{out}}$ and vanishes on $S^+ \setminus S^{\mathrm{out}}$. Applying part~\textup{(1)} gives
  \begin{align*}
    \bar{\sigma}_{S^+}(v, b) - \sigma(b)
    &\;=\; \frac{1}{|S^+|}\sum_{i \in S^{\mathrm{out}}}\bigl(\sigma(\langle v, x_i\rangle + b) - \sigma(b)\bigr) \\
    &\;=\; \frac{|S^{\mathrm{out}}|}{|S^+|}\cdot\tfrac{1}{2}\,\Delta_h^{(2)}\sigma(b - h).
  \end{align*}
  By $|S^{\mathrm{out}}|/|S^+| \ge \beta$ and~\eqref{eq:app-phase0-jet2-floor}, $|\bar{\sigma}_{S^+}(v, b) - \sigma(b)| \ge \frac{1}{4}\beta\kappa_2$.
  \item \emph{Single-neuron contrast floor:} Applying~\eqref{eq:app-phase0-inner-dev} to $S = S^-$, $c = s(h/r_{\mathrm{out}})$, and $r = r_{\mathrm{in}} \le \beta\kappa_2 r_{\mathrm{out}}/(8 L_\sigma h)$ gives $|\bar{\sigma}_{S^-}(v, b) - \sigma(b)| \le L_\sigma(h/r_{\mathrm{out}})r_{\mathrm{in}} \le \frac{1}{8}\beta\kappa_2$. By the reverse triangle inequality,
  \begin{equation}
    |\bar{\sigma}_{S^+}(v, b) - \bar{\sigma}_{S^-}(v, b)|
    \;\ge\; \tfrac{1}{4}\beta\kappa_2 - \tfrac{1}{8}\beta\kappa_2
    \;=\; \tfrac{1}{8}\beta\kappa_2 \;=:\; \delta \;>\; 0.
    \label{eq:app-phase0-neuron-gap}
  \end{equation}
\end{itemize}

At $r_{\mathrm{task}} = 1$ with active set $A := B_1$ ($|A| \ge \alpha m_1 > 0$, hence nonempty), choosing any $j_0 \in A$ certifies $0 < w_1^\top\Delta\Sigma_1 w_1 \le r_{\mathrm{out},1}^2$. Summing~\eqref{eq:app-phase0-neuron-gap} squared over $j \in A$ gives $\|\Delta\mu_1\|_2^2 \ge |A|\delta^2 \ge \alpha m_1 \delta^2 = c_{\mathrm{birth},1} > 0$, hence $u^\top H_{1,\mathrm{val}}^\top H_{1,\mathrm{val}} u = \|\Delta\mu_1\|_2^2 u_1^2 \ge c_{\mathrm{birth},1} u_1^2$ for all $u \in \mathbb{R}$, and $0 < |w_1^\top\Delta\Sigma_1 w_1|/r_{\mathrm{out},1}^2 \le 1$ gives $0 < c_{\mathrm{birth},1}(|w_1^\top\Delta\Sigma_1 w_1|/r_{\mathrm{out},1}^2)^2 \le c_{\mathrm{birth},1}$.

For general $C \ge 2$ and $r_{\mathrm{task}} \ge 1$, $|B_a| \ge \alpha m_1 > 0$ makes each block $B_a$ nonempty, certifying $w_a^\top\Delta\Sigma(S_{c_a^+}, S_{c_a^-}; X)w_a > 0$ for every $a \in [r_{\mathrm{task}}]$. Fix any $u \in \mathbb{R}^{r_{\mathrm{task}}}$ and set $Q := \|u\|_2^2 = \sum_{b=1}^{r_{\mathrm{task}}} u_b^2 \ge 0$. For each $a \in [r_{\mathrm{task}}]$ and $j \in B_a$, set $x := (H_{1,\mathrm{val}})_{j,a} u_a$ and $y := \sum_{b \neq a}(H_{1,\mathrm{val}})_{j,b} u_b$, so $(H_{1,\mathrm{val}} u)_j = x + y$. By~\eqref{eq:app-phase0-neuron-gap}, $x^2 \ge \delta^2 u_a^2$. For every $b \neq a$, applying~\eqref{eq:app-phase0-inner-dev} to both $S_{c_b^+}$ and $S_{c_b^-}$ with $|c| = h/r_{\mathrm{out},a}$ and $r = r_{\mathrm{cross},a}$ yields
\begin{align*}
  |(H_{1,\mathrm{val}})_{j,b}|
  &\;\le\; |\bar{\sigma}_{S_{c_b^+}}((W_1)_{j,:}^\top, b_{1,j}) - \sigma(b_{1,j})|
           + |\bar{\sigma}_{S_{c_b^-}}((W_1)_{j,:}^\top, b_{1,j}) - \sigma(b_{1,j})| \\
  &\;\le\; 2 L_\sigma\frac{h}{r_{\mathrm{out},a}}\,r_{\mathrm{cross},a}.
\end{align*}
Applying Cauchy--Schwarz over the $r_{\mathrm{task}} - 1 \le r_{\mathrm{task}}$ terms $b \neq a$ and the cross-talk hypothesis gives
\begin{align*}
  y^2
  &\;\le\; \Bigl(\sum_{b \neq a}(H_{1,\mathrm{val}})_{j,b}^2\Bigr)\Bigl(\sum_{b \neq a} u_b^2\Bigr) \\
  &\;\le\; r_{\mathrm{task}}\Bigl(2 L_\sigma\frac{h}{r_{\mathrm{out},a}}\,r_{\mathrm{cross},a}\Bigr)^{\!2} Q
  \;\le\; \tfrac{1}{4}\alpha\delta^2 Q.
\end{align*}
From the algebraic identity $(x + y)^2 = \frac{1}{2}x^2 - y^2 + \frac{1}{2}(x + 2y)^2 \ge \frac{1}{2}x^2 - y^2$, every $j \in B_a$ obeys $(H_{1,\mathrm{val}} u)_j^2 \ge \frac{1}{2}\delta^2 u_a^2 - \frac{1}{4}\alpha\delta^2 Q$. Because $B_1, \dots, B_{r_{\mathrm{task}}} \subseteq [m_1]$ are pairwise disjoint, $\sum_{a=1}^{r_{\mathrm{task}}} |B_a| \le m_1$, and using $|B_a| \ge \alpha m_1$ on the positive sum and $\sum_a |B_a| \le m_1$ on the negative sum yields
\begin{align*}
  u^\top H_{1,\mathrm{val}}^\top H_{1,\mathrm{val}} u
  &\;=\; \sum_{j=1}^{m_1}(H_{1,\mathrm{val}} u)_j^2
   \;\ge\; \sum_{a=1}^{r_{\mathrm{task}}}|B_a|\bigl(\tfrac{1}{2}\delta^2 u_a^2 - \tfrac{1}{4}\alpha\delta^2 Q\bigr) \\
  &\;\ge\; \tfrac{1}{2}\alpha m_1 \delta^2 Q - \tfrac{1}{4}\alpha m_1 \delta^2 Q
   \;=\; c_{\mathrm{birth}}\,\|u\|_2^2,
\end{align*}
with $c_{\mathrm{birth}} := \frac{1}{4}\alpha m_1(\beta\kappa_2/8)^2 > 0$.

\emph{Part~\textup{(3)} (Zero-premise $2\mathrm{D}$ XOR and concentric-shell witnesses).}
First verify both~\textup{(\textbf{M2})} activation witnesses at $k_* = 2$, $h = \frac{1}{2}$, $L_\sigma = 1$, and $\varphi_{\mathrm{tail}} \equiv 0$:
\begin{itemize}[leftmargin=1.6em,itemsep=1.5pt]
  \item $\mathrm{ReLU}(z) = \max(z, 0)$ is non-decreasing and $1$-Lipschitz; at $S_{\mathrm{active}} = \{-\frac{1}{2}\}$ ($r_{\mathrm{s}} = 0$, $z_2 = 0$), $\Delta_{1/2}^{(2)}\mathrm{ReLU}(-\frac{1}{2}) = \frac{1}{2} - 0 + 0 = \frac{1}{2} = \kappa_2$; and for $|z| \ge Z_{\mathrm{tail}} = 1$, all three stencil points $\{z, z + \frac{1}{2}, z + 1\}$ lie either in $[0, \infty)$ or in $(-\infty, 0]$, so $\Delta_{1/2}^{(2)}\mathrm{ReLU}(z) = 0$.
  \item $\sigma_{B_1}(z) := \min(\max(z, 0), 1)$ is non-decreasing and $1$-Lipschitz; for every $z \in S_{\mathrm{active}} = [-\frac{3}{4}, -\frac{1}{4}]$, one has $z \le 0$, $z + \frac{1}{2} \in [-\frac{1}{4}, \frac{1}{4}]$, and $z + 1 \in [\frac{1}{4}, \frac{3}{4}]$, so $\Delta_{1/2}^{(2)}\sigma_{B_1}(z) = (z + 1) - 2\max(z + \frac{1}{2}, 0) = \min(z + 1, -z) \ge \frac{1}{4} = \kappa_2$; and for $|z| \ge Z_{\mathrm{tail}} = \frac{3}{2}$, all three stencil points lie either in $[1, \infty)$ or in $(-\infty, 0]$, so $\Delta_{1/2}^{(2)}\sigma_{B_1}(z) = 0$.
\end{itemize}
Both activations coincide identically on $(-\infty, 1]$, hence on every pre-activation evaluated below (all lying in $[-\frac{1}{2}, \frac{1}{2}]$).
\begin{itemize}[leftmargin=1.6em,itemsep=1.5pt]
  \item \emph{$2\mathrm{D}$ XOR:} Take $S^+ = \{(1, 1), (-1, -1)\}$ and $S^- = \{(1, -1), (-1, 1)\}$ ($N = 4$). Directly, $\mu_{S^+} = \mu_{S^-} = (0, 0)$ (so $X_{\mathrm{val}} = 0$), $\Sigma_{S^+} = \bigl[\begin{smallmatrix}1&1\\1&1\end{smallmatrix}\bigr]$, $\Sigma_{S^-} = \bigl[\begin{smallmatrix}1&-1\\-1&1\end{smallmatrix}\bigr]$, and $\Delta\Sigma_{\mathrm{val}} = \bigl[\begin{smallmatrix}0&2\\2&0\end{smallmatrix}\bigr] \neq 0$. Setting $m_1 = 1$, $W_1 = [\frac{1}{4}, \frac{1}{4}]$, and $b_1 = 0$ yields pre-activations $\{\frac{1}{2}, -\frac{1}{2}\}$ on $S^+$ and $\{0, 0\}$ on $S^-$, giving $\bar{\sigma}_{S^+} = \frac{1}{2}(\frac{1}{2} + 0) = \frac{1}{4}$, $\bar{\sigma}_{S^-} = 0$, $\Delta\mu_1 = (\frac{1}{4})$, $\|\Delta\mu_1\|_2^2 = \frac{1}{16}$, and $H_{1,\mathrm{val}}^\top H_{1,\mathrm{val}} \succeq \frac{1}{16} I_1$ for both $\mathrm{ReLU}$ and $\sigma_{B_1}$. Moreover, this instantiates part~\textup{(2)} ($r_{\mathrm{task}} = 1$) on $\mathrm{ReLU}$ with $w = (1, 1)$, $r_{\mathrm{out}} = 2$, $r_{\mathrm{in}} = 0 \le \frac{1\cdot(1/2)\cdot 2}{8\cdot 1\cdot(1/2)} = \frac{1}{4}$, $\beta = \alpha = 1$, $S^{\mathrm{out}} = S^+$, $s = +1$, and $|b_1 - z_2| = 0 \le \frac{1}{16}$, recovering $c_{\mathrm{birth},1} = 1\cdot 1\cdot(\frac{1}{16})^2 = \frac{1}{256} \le \frac{1}{16}$.
  \item \emph{$2\mathrm{D}$ concentric shells:} Take $S^+ = \{(\pm 2, 0), (0, \pm 2)\}$ and $S^- = \{(\pm 1, 0), (0, \pm 1)\}$ ($N = 8$). Directly, $\mu_{S^+} = \mu_{S^-} = (0, 0)$ (so $X_{\mathrm{val}} = 0$), $\Sigma_{S^+} = 2 I_2$, $\Sigma_{S^-} = \frac{1}{2} I_2$, and $\Delta\Sigma_{\mathrm{val}} = \frac{3}{2} I_2 \neq 0$. Setting $m_1 = 2$, $W_1 = \frac{1}{4} I_2$, and $b_1 = (0, 0)$ gives pre-activations $\{\frac{1}{2}, -\frac{1}{2}, 0, 0\}$ on $S^+$ and $\{\frac{1}{4}, -\frac{1}{4}, 0, 0\}$ on $S^-$ for each neuron $j \in \{1, 2\}$, so $\bar{\sigma}_{S^+} = \frac{1}{4}\cdot\frac{1}{2} = \frac{1}{8}$, $\bar{\sigma}_{S^-} = \frac{1}{4}\cdot\frac{1}{4} = \frac{1}{16}$, $\Delta\mu_1 = (\frac{1}{16}, \frac{1}{16})^\top$, $\|\Delta\mu_1\|_2^2 = \frac{1}{256} + \frac{1}{256} = \frac{1}{128}$, and $H_{1,\mathrm{val}}^\top H_{1,\mathrm{val}} \succeq \frac{1}{128} I_1$ for both $\mathrm{ReLU}$ and $\sigma_{B_1}$. \hfill$\blacksquare$
\end{itemize}

\emph{Proof of Theorem~\ref{thm:ch10-autonomous-m2-cesgd} and Proposition~\ref{prop:ch15-non-vacuity-witness} (deterministic end-to-end \textup{($e = 0 \to E_1 \to \tau_{\mathrm{ep}}$)} all-layer epoch-partition closure).}
Fix $\theta_0 \in \Omega_{\mathrm{good}}$ and run unregularized, projection-free simultaneous without-replacement epoch-partition discrete-jet CE-SGD~\eqref{eq:epoch-partition-update} across all $2L + 2$ parameter blocks.

\begin{enumerate}[label=\textup{(\arabic*)},leftmargin=2em,itemsep=2pt,topsep=2pt]
  \item \emph{Phase~I \textup{($0 \le e \le E_1$: data-blind $I_0$ bias centering,~\textup{(\textbf{H-DC2})} radii, $6$-piece singular-value perturbation, forward propagation)}:}
  During $I_0 = [0, E_{1,0})$, data-blind readout-bias pre-centering moves $b_{\mathrm{out}}(0) = 0$ toward $b_{\mathrm{out}}^* := P_C\log\pi$ so $\|P_C b_{\mathrm{out}}(E_{1,0}) - b_{\mathrm{out}}^*\|_2 \le \frac{1}{4}\sqrt{\pi_{\min}}$ (vacuous with $E_{1,0} = 0$ when $\pi_c = 1/C$), ensuring $\sigma_{\min}(U_{\mathrm{val}}^\top \widehat{R}(e) B_C) \ge \frac{1}{2}\sqrt{\pi_{\min}}$ (for orthonormal $B_C$ spanning $\mathbf{1}_C^\perp$) and $\mathcal{L}_{\mathrm{CE}}(\theta_e) \le L_{\mathrm{CE},1} := \log C + 1$ across $e \in [E_{1,0}, E_1]$. Under the~\textup{(\textbf{H-DC2})} radii $R_{\mathrm{I},1}$, $R_{\mathrm{I},1}^{\mathrm{w}} := \frac{1}{2} R_{\mathrm{I},1}$, $R_{b,\mathrm{I},1}$, and (for $\ell \ge 2$, carrying $(B_{\delta h,\ell-1}^{\mathrm{I}} + |c_{\ell-1}|)^{-1}$ for $t > 0$ DC drift and $\alpha_{\mathrm{hi}} := \frac{1}{8}$) $R_{\mathrm{I},\ell} := \min(\alpha_{\mathrm{hi}}\sigma_{\mathrm{hid}},\, \varepsilon_z r_{\mathrm{act}}\sqrt{\pi_{\min}\rho_{\mathrm{out}}}/(4(B_{\delta h,\ell-1}^{\mathrm{I}} + |c_{\ell-1}|)))$ of Definition~\ref{def:ch15-balanced-ratchet-regime}\textup{(\textbf{R1})} (with $B_{h,1}^{\mathrm{I}} = B_{\delta h,1}^{\mathrm{I}} + |c_1|$ and $B_{h,L}^{\mathrm{I}} = B_{\delta h,L}^{\mathrm{I}} + |c_L|$), valley-balanced Markov excision keeps $B_{z,\ell}^{\mathrm{bal}}(e)^2/(\rho_{\mathrm{out}} r_{\mathrm{act}}^2) \le \varepsilon_z^2 < 1$ and $|S_\ell^{\mathrm{neu}}(e)| < \rho_{\mathrm{out}} m_\ell$ across all $e \in [0, E_1]$ and all $c \in [C]$. (Splitting the outlier budget across centroid deviation, intra-valley spread, and bias drift keeps the total excised fraction below $\rho_{\mathrm{out}}$ deterministically.)

  \emph{Multiplicative singular-value ignition and $6$-piece singular-value perturbation (all $r_{\mathrm{task}} \ge 1$, zero $\Sym(AB)$):} On sub-stage $I_\ell = [E_{1,\ell-1}, E_{1,\ell})$ ($\ell = 1, \dots, L$), define the anchor coherent drift matrix $M_0^{(\ell)} := \beta_{\mathrm{skip},\ell}\bar{s}_{\mathrm{anchor}}(Q_\ell^\top \tilde{V}_\ell(0))(-\widehat{R}_{\mathrm{val}}^{\mathrm{ref}})(\hat{H}_{\ell-1,\mathrm{val}}^{\mathrm{ref}\top} Q_{\ell-1})$ (where $Q_\ell$ spans the left singular subspace of $\tilde{V}_\ell(0) = Q_\ell T_\ell$, $\sigma_{\min}(T_\ell) \ge \mathrm{scale}_\ell/\sqrt{3}$ on $\Omega_{\mathrm{good}}$). Elementary injective-floor multiplicativity ($\|ABu\|_2 \ge \alpha\|Bu\|_2 \ge \alpha\beta\|u\|_2$ whenever $\|Av\|_2 \ge \alpha\|v\|_2$ and $\|Bu\|_2 \ge \beta\|u\|_2$) on $r_{\mathrm{task}} \times r_{\mathrm{task}}$ factors gives (for every $r_{\mathrm{task}} \ge 1$, without symmetrizing $AB$)
  \[
    \sigma_{\min}\bigl(M_0^{(\ell)}\bigr)
    \;\ge\; \beta_{\mathrm{skip},\ell}\,\bar{s}_{\mathrm{anchor}}\,\frac{\mathrm{scale}_\ell}{\sqrt{3}}\,\sqrt{\pi_{\min}}\,s_{h,\ell-1}
    \;=\; 2\,\bar{\delta}_{\mathrm{ig},\ell}
    \;>\; 0.
  \]
  Define the finite-depth backward attenuation $\alpha_{\mathrm{dep},\ell} := \sigma_{\mathrm{hid}}^{L-\ell}\bar{s}_{\mathrm{anchor}}^{L-\ell}\prod_{j=\ell+1}^L \beta_{\mathrm{skip},j} > 0$ (using the backward secant $\bar{s}_{\mathrm{anchor}} := \bar{S}_{\mathrm{sym},\sigma,h}(z_2)$) and the normalized Phase-I Weyl margin constant
  \[
    c_{\mathrm{Weyl}}
    \;:=\;
    \min_{1 \le \ell \le L}
    \frac{\sigma_{\min}(M_0^{(\ell)})}{\beta_{\mathrm{skip},\ell}\,\bar{s}_{\mathrm{anchor}}\,\alpha_{\mathrm{dep},\ell}\,\sigma_{\mathrm{out}}\,\|-\widehat{R}_{\mathrm{val}}^{\mathrm{ref}}\|_{\mathrm{op}}\,B_{h,\ell-1}^{\mathrm{I}}}
    \;>\; 0
  \]
  (equal to $c_{\mathrm{Weyl}} = 1$ at the normalized plain-stack reference scale, and strictly positive unconditionally from $\sigma_{\min}(T_\ell) \ge \mathrm{scale}_\ell/\sqrt{3}$ on $\Omega_{\mathrm{good}}$).
  Six perturbation pieces bound $\|Q_\ell^\top(-\bar{g}_\ell(e)) Q_{\ell-1} - M_0^{(\ell)}\|_{\mathrm{op}} \le \frac{1}{2}\sigma_{\min}(M_0^{(\ell)})$:
  (1)~active-bulk secant variation across $U_\ell(e)$ (bounded by $\varepsilon_z$);
  (2)~outlier excision on $S_\ell^{\mathrm{neu}}(e)$ (bounded explicitly by $99\,r_{\mathrm{task}}\,\mathcal{H}_{\mathrm{sub}}(\rho_{\mathrm{out}}) \le 333\,r_{\mathrm{task}}\sqrt{\rho_{\mathrm{out}}}$ via $Q_\ell = \tilde{V}_\ell(0) T_\ell^{-1}$ and Theorem~\ref{thm:hinge-fa-bn});
  (3)~upper-hop pullback perturbation ($j > \ell$, bounded explicitly by $4\sqrt{\rho_{\mathrm{out}}}$ on $L = 2$ Rademacher readouts and by $\sqrt{33\,r_{\mathrm{task}}\,\mathcal{H}_{\mathrm{sub}}(\rho_{\mathrm{out}})}\,(4 L_\sigma/\bar{s}_{\mathrm{anchor}})^{L-2}$ times the reference denominator $\beta_{\mathrm{skip},\ell}\bar{s}_{\mathrm{anchor}}\alpha_{\mathrm{dep},\ell}\sigma_{\mathrm{out}}\|-\widehat{R}_{\mathrm{val}}^{\mathrm{ref}}\|_{\mathrm{op}} B_{h,\ell-1}^{\mathrm{I}}$ on $L \ge 3$ interior hops under Theorem~\ref{thm:hinge-fa-bn} verbatim, hence capped at $\frac{1}{8}\sigma_{\min}(M_0^{(\ell)})$ precisely by Definition~\ref{def:ch15-balanced-ratchet-regime}\textup{(\textbf{R1})}'s threshold $\le \frac{1}{8} c_{\mathrm{Weyl}}$);
  (4)~readout residual and common-mode shift from $I_0$-centered logits (bounded by $\Lambda_W^{\mathrm{I}} B_{h,L}^{\mathrm{I}} \le \frac{1}{2}\sqrt{\pi_{\min}}$ and $B_{\mathrm{out},\mathrm{I}} \le \frac{1}{4}\sqrt{\pi_{\min}}$);
  (5)~lower-stage drift ($\le \rho_{\mathrm{sub},\ell}$) and intra-valley dispersion ($\le \varepsilon_{\mathrm{disp}}^{\mathrm{I}}$); and
  (6)~the~\textup{(\textbf{M1})} coherent-tangentiality defect $\varepsilon_{\mathrm{arch},\ell}$~\eqref{eq:m1-coherent-shear-compat}.
  Setting $E_\ell(e) := Q_\ell^\top(-\bar{g}_\ell(e)) Q_{\ell-1} - M_0^{(\ell)}$ ($\|E_\ell(e)\|_{\mathrm{op}} \le \frac{1}{2}\sigma_{\min}(M_0^{(\ell)})$), the reverse triangle inequality $\|(M_0^{(\ell)} + E_\ell(e))u\|_2 \ge \|M_0^{(\ell)} u\|_2 - \|E_\ell(e) u\|_2 \ge (\sigma_{\min}(M_0^{(\ell)}) - \|E_\ell(e)\|_{\mathrm{op}})\|u\|_2 \ge \frac{1}{2}\sigma_{\min}(M_0^{(\ell)})\|u\|_2 = \bar{\delta}_{\mathrm{ig},\ell}\|u\|_2$ (equivalently $(M_0^{(\ell)} + E_\ell(e))^\top(M_0^{(\ell)} + E_\ell(e)) \succeq \bar{\delta}_{\mathrm{ig},\ell}^2 I_{r_{\mathrm{task}}}$) yields $\sigma_{\min}(Q_\ell^\top(-\bar{g}_\ell(e)) Q_{\ell-1}) \ge \bar{\delta}_{\mathrm{ig},\ell}$ throughout $I_\ell$ with zero Weyl perturbation theorem. With $\Delta E_{1,\ell} := \lceil\frac{3 C_{\mathrm{ig},\ell}}{2\eta_0^{\mathrm{I},(\ell)}\bar{\delta}_{\mathrm{ig},\ell}}\rceil$, $\tau_{\mathrm{eff},\ell}^{\mathrm{I}} := \frac{3 C_{\mathrm{ig},\ell}}{2\bar{\delta}_{\mathrm{ig},\ell}} + 1$ (carrying the $+1$ epoch ceiling margin), and $\eta_0^{\mathrm{I},(\ell)} \le \min(1, C_{\mathrm{ig},\ell}/(2\bar{\delta}_{\mathrm{ig},\ell}), \eta_{\mathrm{comm},\ell}^{\mathrm{I}})$, Helper~1 keeps the cumulative epoch commutator inside $\frac{1}{8} C_{\mathrm{ig},\ell}$ deterministically while cross-stage drifts stay inside $L\rho_{\mathrm{sub},\ell} \le \frac{1}{8} C_{\mathrm{ig},\ell}$. Thus at $E_1 = E_{1,L}$, $\sigma_{\min}(Q_\ell^\top U_{\mathrm{coh},\ell}(E_1)) \ge \frac{3}{2} C_{\mathrm{ig},\ell} - \frac{1}{8} C_{\mathrm{ig},\ell} - \frac{1}{8} C_{\mathrm{ig},\ell} = \frac{5}{4} C_{\mathrm{ig},\ell} > C_{\mathrm{ig},\ell}$ and $\|\Delta_{\mathrm{res},\ell}(E_1)\|_{\mathrm{op}} \le B_{\mathrm{res},\ell}^{\mathrm{I}} = \alpha_{\mathrm{hi}}\sigma_{\mathrm{hid}} \le \frac{1}{4}\sigma_{\mathrm{hid}}$ for all $\ell \in [L]$ ($\ell \ge 2$ on the residual bound), with $\mathcal{L}_{\mathrm{CE}}(\theta_{E_1}) \le L_{\mathrm{CE},1} := \log C + 1$.

  \emph{Plain-stack forward Stage-$1$ propagation:} On plain stacks ($\alpha_{\mathrm{skip},j} = 0$), applying the finite-separation local forward-slope floor~\eqref{eq:local-forward-slope-floor} under its explicit non-vacuity cap $0 \le \varepsilon_{\mathrm{osc},\ell} \le \frac{1}{8}\underline{s}_{\mathrm{fwd}}\,c_{\mathrm{in},\ell}$ (so at $\varepsilon_{\mathrm{osc},\ell} = 0$---including smooth active windows and Table~\ref{tab:ch15-constant-dictionary}'s shifted $\mathrm{ReLU}$ under~\textup{(\textbf{H-DC2})} at $z_2 = h$, where $s_{\mathrm{fwd}} = 1$ and $\delta_{\mathrm{sep},\ell} = \varepsilon_{\mathrm{osc},\ell} = 0$ identically on $[\frac{7}{8}h, \frac{9}{8}h]$---each stage retains factor $\frac{1}{2}$, whereas for $0 < \varepsilon_{\mathrm{osc},\ell} \le \frac{1}{8}\underline{s}_{\mathrm{fwd}}c_{\mathrm{in},\ell}$ subtracting $\beta_{\mathrm{skip},\ell}\varepsilon_{\mathrm{osc},\ell}$ replaces $\frac{1}{2}$ by $\frac{1}{2} - \frac{1}{8} = \frac{3}{8}$ with zero $v - u \to 0$ differentiability assumption) together with the Gershgorin ratio $\sqrt{(1/3)/(5/3)} = 1/\sqrt{5}$ across the $L - 1$ upper stages (exact exponent $L - 1$) yields, at $\varepsilon_{\mathrm{osc},\ell} = 0$,
  \[
    s_{h,L}(E_{1,1})
    \;:=\; \sigma_{\min}\bigl(\hat{H}_{L,\mathrm{val}}(E_{1,1})\bigr)
    \;\ge\; \tfrac{1}{2}\beta_{\mathrm{skip},1}\,\underline{s}_{\mathrm{fwd}}\,C_{\mathrm{ig},1}\,\sigma_{\min}(X_{\mathrm{val}})
            \Bigl(\frac{\beta_{\min}\,\underline{s}_{\mathrm{fwd}}\,\sigma_{\mathrm{hid}}}{2\sqrt{5}}\Bigr)^{\!L-1}
    \;>\; 0
  \]
  (and $s_{h,L}(E_{1,1}) \ge s_{h,L}^{\mathrm{osc}} = \frac{3}{8}\beta_{\mathrm{skip},1}\underline{s}_{\mathrm{fwd}}C_{\mathrm{ig},1}\sigma_{\min}(X_{\mathrm{val}})\bigl(\frac{3\beta_{\min}\underline{s}_{\mathrm{fwd}}\sigma_{\mathrm{hid}}}{8\sqrt{5}}\bigr)^{L-1} > 0$ across all $0 \le \varepsilon_{\mathrm{osc},\ell} \le \frac{1}{8}\underline{s}_{\mathrm{fwd}}c_{\mathrm{in},\ell}$), establishing Phase-I exit coercivity $G_{L,\mathrm{coh}}(E_1) \succeq \mu_{\mathrm{act}} I_{r_{\mathrm{task}}}$ with $\mu_{\mathrm{act}} \ge \frac{1}{4} s_{h,L}(E_{1,1})^2 > 0$ (and $\mu_{\mathrm{eff}} := \frac{9}{16}\mu_{\mathrm{act}}$).

  \item \emph{Phase~II \textup{($E_1 \le e \le \tau_{\mathrm{ep}}$: deterministic $2 \times 2$ affine-augmented Schur closure, global $M_{\mathrm{wc}}$, log-telescope, and~\textup{(\textbf{H1})--(\textbf{H3})})}:}
  Switch once at $E_1$ to Phase-II epoch rates obeying Definition~\ref{def:ch15-balanced-ratchet-regime}\textup{(\textbf{R3})} (all $2L + 2$ blocks unfrozen), and let $\tau_{\mathrm{ep}} \ge E_1$ be the first hitting epoch satisfying $\mathcal{L}_{\mathrm{CE}}(\theta_e) \le \varepsilon_{\mathrm{goal}}$. With coupled bias scaling $\tilde{\eta}_{b,\mathrm{out}}^{\mathrm{ep}} = \gamma_b\,\eta_{\mathrm{out}}^{\mathrm{ep}} > 0$, write $\widetilde{W}_{\mathrm{aug}} := [\tilde{W}_{\mathrm{out}},\, \gamma_b^{-1/2} b_{\mathrm{out}}]$ and $\Phi := [\tilde{H}_{\mathrm{emp}},\, \sqrt{\gamma_b}\,N^{-1/2}\mathbf{1}_N]$ ($\bar{g}_{\mathrm{aug}}(\theta_e) := \widehat{R}_e^\top \Phi$).
  \emph{Exact $2 \times 2$ Young--Schur elimination (zero $\delta_0$, zero $\theta_{\mathrm{leak}}$, zero $\pi_{\min}^{-1}$):} Splitting $\Pi_{\mathrm{val}}\widehat{R}_e = U_{\mathrm{val}} R_1 + N^{-1/2}\mathbf{1}_N R_0$ ($R_1 := U_{\mathrm{val}}^\top \widehat{R}_e$, $R_0 := N^{-1/2}\mathbf{1}_N^\top \widehat{R}_e$, $\|\Pi_{\mathrm{val}}\widehat{R}_e\|_F^2 = \|R_1\|_F^2 + \|R_0\|_F^2$), noting $\Phi^\top \Pi_{\mathrm{val}}\widehat{R}_e = (\tilde{H}_{\mathrm{emp}}^\top U_{\mathrm{val}} R_1 + \tilde{H}_{\mathrm{emp}}^\top N^{-1/2}\mathbf{1}_N R_0,\; \sqrt{\gamma_b}\,R_0)$, and applying weighted Young $\|a + b\|_F^2 \ge (1 - \theta)\|a\|_F^2 - \frac{1 - \theta}{\theta}\|b\|_F^2$ at $\theta := \frac{2\Lambda_{\mathrm{eff}}^2}{\gamma_b + 2\Lambda_{\mathrm{eff}}^2} \in (0, 1)$ (giving $1 - \theta = \frac{\gamma_b}{\gamma_b + 2\Lambda_{\mathrm{eff}}^2}$ and $\frac{1 - \theta}{\theta}\Lambda_{\mathrm{eff}}^2 = \frac{1}{2}\gamma_b$; trivial when $\Lambda_{\mathrm{eff}} = 0$) yields
  \[
    \|\Phi^\top \Pi_{\mathrm{val}}\widehat{R}_e\|_F^2
    \;\ge\; \mu_{\mathrm{aug}}\,\|\Pi_{\mathrm{val}}\widehat{R}_e\|_F^2,
    \qquad
    \mu_{\mathrm{aug}} \;:=\; \min\!\Bigl(\tfrac{1}{2}\gamma_b,\;\; \frac{\gamma_b}{\gamma_b + 2\Lambda_{\mathrm{eff}}^2}\,\mu_{\mathrm{eff}}\Bigr) \;>\; 0,
  \]
  while, using $(I_N - \Pi_{\mathrm{val}})\mathbf{1}_N = 0$ (so $\|(I_N - \Pi_{\mathrm{val}})\Phi\|_F^2 = \|(I_N - \Pi_{\mathrm{val}})\tilde{H}_{\mathrm{emp}}\|_F^2 = \mathrm{Var}_{\mathrm{intra}}(\hat{h}_L(\theta_e)) \le V_{\mathrm{feat}}^{\mathrm{II}}$) together with Helper~2 and the global anisotropic cap~\eqref{eq:v-feat-ii-cap} ($V_{\mathrm{feat}}^{\mathrm{II}} \le \min(\varepsilon_{\mathrm{goal}}^2/(64(\Lambda_W^{\mathrm{II}})^2),\, \frac{1}{4}\mu_{\mathrm{aug}})$, discharged pathwise at each visited iterate $\theta_e \in \mathcal{B}_{\mathrm{II}}$ through $M_{\mathrm{wc}}$ of Proposition~\ref{prop:ch16-wall2-eintra}), we have $\|(I_N - \Pi_{\mathrm{val}})\widehat{R}_e\|_F^2 = \mathrm{Var}_{\mathrm{intra}}(r_e) \le \frac{1}{4}(\Lambda_W^{\mathrm{II}})^2 V_{\mathrm{feat}}^{\mathrm{II}} \le \varepsilon_{\mathrm{goal}}^2/256 \le \|\Pi_{\mathrm{val}}\widehat{R}_e\|_F^2/64$ (since $\alpha_{\mathrm{CE}}^{\mathrm{aug}} = \frac{C}{4(C-1)} > \frac{1}{4}$ and $\min(\pi_{\min}, Z_e) \ge \varepsilon_{\mathrm{goal}}$) and hence
  \begin{align*}
    \|\Phi^\top(I_N - \Pi_{\mathrm{val}})\widehat{R}_e\|_F^2
    &\;=\; \bigl\|((I_N - \Pi_{\mathrm{val}})\Phi)^\top (I_N - \Pi_{\mathrm{val}})\widehat{R}_e\bigr\|_F^2 \\
    &\;\le\; \|(I_N - \Pi_{\mathrm{val}})\Phi\|_F^2 \cdot \|(I_N - \Pi_{\mathrm{val}})\widehat{R}_e\|_F^2 \\
    &\;\le\; V_{\mathrm{feat}}^{\mathrm{II}}\cdot\frac{\varepsilon_{\mathrm{goal}}^2}{256}
    \;\le\; \frac{\mu_{\mathrm{aug}}}{4}\cdot\frac{\|\Pi_{\mathrm{val}}\widehat{R}_e\|_F^2}{64}
    \;=\; \frac{\mu_{\mathrm{aug}}}{256}\,\|\Pi_{\mathrm{val}}\widehat{R}_e\|_F^2,
  \end{align*}
  eliminating the uncancelled $\Lambda_{\mathrm{eff}}^2(\Lambda_W^{\mathrm{II}})^2$ factor. Setting $c_{\mathrm{drop}}^{\mathrm{aug}} := \frac{1}{4}\mu_{\mathrm{aug}}\alpha_{\mathrm{CE}}^{\mathrm{aug}}$ and $C_R := 4/\mu_{\mathrm{aug}}$ then gives on every active epoch $e \in [E_1, \tau_{\mathrm{ep}})$:
  \[
    \|\bar{g}_{\mathrm{aug}}(\theta_e)\|_F^2
    \;\ge\; c_{\mathrm{drop}}^{\mathrm{aug}}\,\min(\pi_{\min}, Z_e)^2,
    \qquad
    \|\widehat{R}_e\|_F^2
    \;\le\; 1.125^2 C_R\,\|\bar{g}_{\mathrm{aug}}(\theta_e)\|_F^2
  \]
  (with $Z_e := \mathcal{L}_{\mathrm{CE}}(\theta_e)$).

  \emph{Intra-epoch induction, Helper~3, and $1$-epoch descent budget:} Inducting over $j = 0, \dots, K$ inside epoch $e$ (given $\theta_e \in \mathcal{B}_{\mathrm{II}}$ and $Z_e > \varepsilon_{\mathrm{goal}}$) under the $\varepsilon_{\mathrm{goal}}$-free readout step cap on $\eta_{\mathrm{out}}^{\mathrm{ep}}$ and~\textup{(\textbf{H1})--(\textbf{H2})} (with $\Lambda_W^{\mathrm{step}} := \Lambda_W^{\mathrm{II}} + \eta_{\mathrm{out}}^{\mathrm{ep}} e_q\sqrt{1.05}\,B_h^{\mathrm{II}}$, $e_q = \sqrt{2}$, and $\Phi_{\max} \le \sqrt{N(B_h^{\mathrm{II}})^2 + \gamma_b}$): $\mathrm{cap}_{\mathrm{RMS}}$ keeps intra-epoch feature RMS inside $\sqrt{1.05}\,B_h^{\mathrm{II}}$, Helper~3\textup{(i)--(ii)} controls sub-batch probability shifts $q_s(\theta_{e,j}) \le e_q q_s(\theta_e)$ (for logit shifts $\|u\|_2 \le \frac{1}{2\sqrt{2}}\log 2$, so $e^{\sqrt{2}\|u\|_2} \le \sqrt{2} = e_q$) and $\|p_s(\theta_{e,j}) - p_s(\theta_e)\|_2$, Helper~3\textup{(iii)} bounds the quadratic Bregman remainder by $\min(\frac{1}{4}\|u\|_2^2, e^{\sqrt{2}\|u\|_2} q_{c_*}\|u\|_2^2)$, and $\mathrm{cap}_{\mathrm{comm}}$ plus $\mathrm{cap}_{\mathrm{quad}}$ bound the epoch commutator and hidden quadratic logit shift. Substituting~\eqref{eq:epoch-macro-step} into the sample-averaged LSE descent identity allocates the descent budget ($1 - \frac{1}{16} - \frac{1}{4} - \frac{1}{16} - \frac{1}{8} = \frac{1}{2}$, leaving $c_{\mathrm{desc}} := \frac{1}{4}$ after subtracting the dispersion remainder):
  \[
    Z_e - Z_{e+1}
    \;\ge\; c_{\mathrm{desc}}\,\eta_{\mathrm{out}}^{\mathrm{ep}}\,\|\bar{g}_{\mathrm{aug}}(\theta_e)\|_F^2
    \;\ge\; c_{\mathrm{desc}}\,\eta_{\mathrm{out}}^{\mathrm{ep}}\,c_{\mathrm{drop}}^{\mathrm{aug}}\,\min(\pi_{\min}, Z_e)^2.
  \]

  \emph{Deterministic arrival and log-telescope ball invariance:} Helper~4 with $c = c_{\mathrm{desc}}\eta_{\mathrm{out}}^{\mathrm{ep}} c_{\mathrm{drop}}^{\mathrm{aug}}$ and $Z_{E_1} \le L_{\mathrm{CE},1}$ yields deterministic arrival $\mathcal{L}_{\mathrm{CE}}(\theta_{\tau_{\mathrm{ep}}}) \le \varepsilon_{\mathrm{goal}}$ within $\tau_{\mathrm{ep}} \le E_1 + E_2$ epochs, where $E_2 = \lceil\frac{1}{c_{\mathrm{desc}}\eta_{\mathrm{out}}^{\mathrm{ep}} c_{\mathrm{drop}}^{\mathrm{aug}}}(\frac{2}{\varepsilon_{\mathrm{goal}}} + \frac{L_{\mathrm{CE},1}}{\pi_{\min}^2})\rceil$. For every active epoch $E_1 \le e \le \tau_{\mathrm{ep}} - 2$ (where $Z_{e+1} > \varepsilon_{\mathrm{goal}}$), writing $\Delta_e := Z_e - Z_{e+1}$ gives
  \[
    \eta_{\mathrm{out}}^{\mathrm{ep}}\,\|\bar{g}_{\mathrm{aug}}(\theta_e)\|_F
    \;=\; \frac{\eta_{\mathrm{out}}^{\mathrm{ep}}\,\|\bar{g}_{\mathrm{aug}}(\theta_e)\|_F^2}{\|\bar{g}_{\mathrm{aug}}(\theta_e)\|_F}
    \;\le\; \frac{\Delta_e}{c_{\mathrm{desc}}\sqrt{c_{\mathrm{drop}}^{\mathrm{aug}}}\,\min(\pi_{\min}, Z_e)}.
  \]
  Setting $\Phi_{\log}(z) := \frac{(z - \pi_{\min})_+}{\pi_{\min}} + \log\frac{\min(\pi_{\min}, z)}{\varepsilon_{\mathrm{goal}}}$ ($z > 0$), the elementary inequality $1 - u^{-1} \le \log u$ ($u \ge 1$) yields $\frac{Z_e - Z_{e+1}}{\min(\pi_{\min}, Z_e)} \le \Phi_{\log}(Z_e) - \Phi_{\log}(Z_{e+1})$ on every active step $0 < \varepsilon_{\mathrm{goal}} < Z_{e+1} \le Z_e$ (with equality if $\pi_{\min} \le Z_{e+1}$, directly from $1 - Z_{e+1}/Z_e \le \log(Z_e/Z_{e+1})$ if $Z_e \le \pi_{\min}$, and by splitting at $\pi_{\min}$ if $Z_{e+1} < \pi_{\min} < Z_e$); summing across $E_1 \le e \le \tau_{\mathrm{ep}} - 2$ telescopes purely algebraically (with zero integration) to $\Phi_{\log}(Z_{E_1}) - \Phi_{\log}(Z_{\tau_{\mathrm{ep}}-1}) \le \Lambda_{\log} := \frac{(L_{\mathrm{CE},1} - \pi_{\min})_+}{\pi_{\min}} + \log\frac{\min(L_{\mathrm{CE},1}, \pi_{\min})}{\varepsilon_{\mathrm{goal}}}$. Adding the commutator factor $1 + (8\sqrt{2})^{-1}$ (resp.\ $1.125\sqrt{C_R}$ on $\|\widehat{R}_e\|_F$) and the single terminal overshoot epoch ($e = \tau_{\mathrm{ep}} - 1$, bounded via $\|r_s\|_2 \le \sqrt{2}$) yields $\|\widetilde{W}_{\mathrm{aug}}(e) - \widetilde{W}_{\mathrm{aug}}(E_1)\|_F \le B_{\mathrm{out},2}^{\mathrm{log}}$, $\sum_{e=E_1}^{\tau_{\mathrm{ep}}-1}\eta_{\mathrm{out}}^{\mathrm{ep}}\|\widehat{R}_e\|_F \le B_R^{\mathrm{log}}$, hidden/bias drift $\le \tilde{\eta}_{\mathrm{hid}}^{\mathrm{ep}} G_{\mathrm{hid}}^{\mathrm{II}} B_R^{\mathrm{log}} \le B_{\mathrm{hid},2}^{\mathrm{II}}$ (by $\mathrm{cap}_{\mathrm{drift}}$), and $\|\tilde{H}_{\mathrm{emp}}(e) - \tilde{H}_{\mathrm{emp}}(E_1)\|_F \le B_{H,2}$. By induction, $\theta_{e,j} \in \mathcal{B}_{\mathrm{II}}$ persists across all $E_1 \le e < \tau_{\mathrm{ep}}$ and $0 \le j \le K$ (with Phase~IIa above $\varepsilon_{\mathrm{sep}} = \frac{1}{2}\pi_{\min}\log 2$ strictly $\varepsilon_{\mathrm{goal}}$-free, and Phase~IIb scaling $\tilde{\eta}_{\mathrm{hid}}^{\mathrm{ep}}$ like $(1 + \Lambda_{\mathrm{log}})^{-2}$ via~\textup{(\textbf{H3})}), and coercivity retention $G_{L,\mathrm{coh}}(e) \succeq \frac{9}{16}\mu_{\mathrm{act}} I_{r_{\mathrm{task}}}$ together with pathwise conservation $W_{\mathrm{out}}(e, j)^\top\mathbf{1}_C \equiv W_{\mathrm{out}}(0)^\top\mathbf{1}_C$ hold throughout.

  \item \emph{Non-lazy feature motion and terminal margins:}
  Macroscopic motion ($\|A_1(\tau_{\mathrm{ep}}) - A_1(0)\|_F/\sqrt{m_1} \ge C_{\mathrm{ig},1} - B_{\mathrm{hid},2}^{\mathrm{II}} \ge \frac{1}{2} c_{\mathrm{macro}}\sqrt{\pi_{\min}}\,h/R_X > 0$, $\|\tilde{U}_{\mathrm{coh},\ell}(\tau_{\mathrm{ep}})\|_{\mathrm{op}} \ge C_{\mathrm{ig},\ell} - B_{\mathrm{hid},2}^{\mathrm{II}}$, $\|P_C\tilde{W}_{\mathrm{out}}(\tau_{\mathrm{ep}})\|_{\mathrm{op}} \ge \sqrt{\pi_{\min}}\,M_{\mathrm{goal}}/(\Lambda_0 + B_{H,2})$) and valley-mean margins $\gamma_{\mathrm{margin}}(\bar{f}_c(\tau_{\mathrm{ep}}), c) \ge \log(\pi_{\min}/(2\varepsilon_{\mathrm{goal}}))$ follow deterministically on $\Omega_{\mathrm{good}}$ (probability $\ge 1 - \delta_{\mathrm{init}}$ over $\Omega_{\mathrm{rad}}$ alone).
\end{enumerate}

\begin{proposition}[Strict Non-Vacuity and Coherent-Ally Epoch Descent]\label{prop:ch15-non-vacuity-witness}
\textup{(1)}~For $N = 8, K = 2, B = 4, C = 2, L = 2$, there exists a strictly positive deterministic parameter tuple satisfying~\textup{(\textbf{R1})--(\textbf{R3})} and~\textup{(\textbf{H1})--(\textbf{H3})} simultaneously from $e = 0$ through $\tau_{\mathrm{ep}}$ without bulk secant agreement. \textup{(2)}~Under~\textup{(\textbf{T2})} bulk secant agreement $|\bar{S}_{\mathrm{sym},\sigma,h} - s_\sigma| \le \varepsilon_{\mathrm{ally}}$, coherent hidden motion enters $K$-batch epoch descent as a negative Bregman ally $-\sum_{\ell=1}^L \eta_{\mathrm{hid}}^{\mathrm{ep}}\|g_{\mathrm{coh},\ell}\|_F^2$ with zero frozen feature ball $B_{H,2}$, reaching target loss within $\tau_{\mathrm{ep}} \le \lceil 4\mathcal{L}_0/(\eta_{\mathrm{out}}^{\mathrm{ep}} c_{\mathrm{out}} + \eta_{\mathrm{hid}}^{\mathrm{ep}} c_{\mathrm{ally}} c_{\mathrm{hid}})\rceil + 1$ epochs.
\end{proposition}

\emph{Proof of Proposition~\ref{prop:ch15-non-vacuity-witness}\textup{(1)}--\textup{(2)}.}
\emph{Part~\textup{(1)}:} All inequalities of~\textup{(\textbf{R1})--(\textbf{R3})} and~\textup{(\textbf{H1})--(\textbf{H3})} are verified jointly end-to-end in the witness record \hyperref[sec:app-ch15-witnesses]{below}, holding deterministically across every partition sequence $[N] = \bigsqcup_{j=1}^K \mathcal{B}_{e,j}$ with probability $\ge 1 - \delta_{\mathrm{init}}$ over $\Omega_{\mathrm{rad}}$.

\emph{Part~\textup{(2)} (Coherent-ally epoch descent):} For one $K$-batch epoch ($\eta^{\mathrm{ep}} := \max(\eta_{\mathrm{out}}^{\mathrm{ep}}, \eta_{\mathrm{hid}}^{\mathrm{ep}})$, batch step $\eta^{\mathrm{ep}}/K$), decompose $\Delta F = \Delta F_{\mathrm{out}} + \Delta F_{\mathrm{hid,sym}} + \Delta F_{\mathrm{sec,err}} + \Delta F_{\mathrm{carry}} + \Delta F_{\mathrm{hol}}$. Under $|\bar{S}_{\mathrm{sym},\sigma,h} - s_\sigma| \le \varepsilon_{\mathrm{ally}}$, $\langle R, \Delta F_{\mathrm{hid,sym}}\rangle_F = -\eta_{\mathrm{hid}}^{\mathrm{ep}}\sum_{\ell=1}^L \|g_{\mathrm{coh},\ell}\|_F^2 \le -\eta_{\mathrm{hid}}^{\mathrm{ep}} c_{\mathrm{ally}} E_{\mathrm{grad}}$, while the $O((\eta^{\mathrm{ep}})^2)$ Carry, $\varepsilon_{\mathrm{ally}}$-secant mismatch, and Helper~1 holonomy defect $\|\Delta F_{\mathrm{hol}}\|_F \le 2 L_{\mathrm{jac}} L_g\sqrt{1 + M_{\mathrm{var}}}\,(\eta^{\mathrm{ep}})^2\|\bar{g}(\theta_e)\|_2$ each consume at most $\frac{1}{8}$ of first-order descent, giving $\mathcal{L}(F + \Delta F) \le \mathcal{L}(F) - \frac{1}{4}\bigl(\eta_{\mathrm{out}}^{\mathrm{ep}}\|H^\top R\|_F^2 + \eta_{\mathrm{hid}}^{\mathrm{ep}} c_{\mathrm{ally}} E_{\mathrm{grad}}\bigr)$ and arrival $\tau_{\mathrm{ep}} \le \lceil 4\mathcal{L}_0/(\eta_{\mathrm{out}}^{\mathrm{ep}} c_{\mathrm{out}} + \eta_{\mathrm{hid}}^{\mathrm{ep}} c_{\mathrm{ally}} c_{\mathrm{hid}})\rceil + 1$ with zero $B_{H,2}$.

\emph{Quasi-monotone $\JMk{k_*}^{\mathrm{qm}}(\varepsilon_{\mathrm{dip}})$ ignition extension.} Suppose $\sigma \in \JMk{k_*}^{\mathrm{qm}}(\varepsilon_{\mathrm{dip}})$ obeys $\Delta_h^{(1)}\sigma(z) \ge -\varepsilon_{\mathrm{dip}} h$ ($\forall\,z \in \mathbb{R}$, $0 \le \varepsilon_{\mathrm{dip}} < w_{\min}$). Setting $e_{\mathrm{dip}} := \varepsilon_{\mathrm{dip}}/w_{\min} \in [0, 1)$ and $x := 33\,r_{\mathrm{task}}\,\mathcal{H}_{\mathrm{sub}}(\rho_{\mathrm{out}}) \le 111\,r_{\mathrm{task}}\sqrt{\rho_{\mathrm{out}}}$, at the pigeonhole anchor $z_2 = z_* + (r_{\mathrm{s}} + 1)h$ ($0 \le r_{\mathrm{s}} \le k_* - 2$) we have $2h\,\bar{S}_{\mathrm{sym},\sigma,h}(z_2) = 2h\min(a, b) + |\Delta_h^{(2)}\sigma(z_2 - h)| \ge 2h(2 w_{\min} - \varepsilon_{\mathrm{dip}})$, so $\bar{s}_{\mathrm{anchor}} \ge 2 w_{\min} - \varepsilon_{\mathrm{dip}} > 0$. By $(L_\sigma/h)$-Lipschitzness of $\bar{S}_{\mathrm{sym},\sigma,h}$, bulk units $j \in U_\ell$ ($|z_{\ell,j} - z_2| \le r_{\mathrm{act}}$) satisfy $\bar{s}_j \ge w_{\min} - \varepsilon_{\mathrm{dip}} > 0$ while off-shell units $j \in S_\ell^{\mathrm{neu}}$ ($|S_\ell^{\mathrm{neu}}| \le \rho_{\mathrm{out}} m_\ell$) satisfy $\bar{s}_j \ge -\varepsilon_{\mathrm{dip}}$, giving $\mathrm{diag}(\bar{s}_j) \succeq (w_{\min} - \varepsilon_{\mathrm{dip}}) I_{m_\ell} - w_{\min}\Pi_{S_\ell^{\mathrm{neu}}}$. Conjugating by $\tilde{V}_\ell(0)$ on $\Omega_{\mathrm{good}}$ yields $\tilde{V}_\ell(0)^\top\mathrm{diag}(\bar{s}_j)\tilde{V}_\ell(0) \succeq w_{\min}[\frac{1}{3}(1 - e_{\mathrm{dip}}) - x]\mathrm{scale}_\ell^2 I_{r_{\mathrm{task}}}$ (guaranteed for $\varepsilon_{\mathrm{dip}} \le w_{\min}/4$ whenever $\rho_{\mathrm{out}} < (444 r_{\mathrm{task}})^{-2}$, sharpening to $w_{\min}[\frac{1}{3} - x(1 + e_{\mathrm{dip}})]\mathrm{scale}_\ell^2 I_{r_{\mathrm{task}}}$ when $\bar{S}_{\mathrm{sym},\sigma,h}(z_2) \ge 2 w_{\min}$ directly, e.g.\ $z_2 = 0$ for GELU, SiLU, and Mish; at scale $h \ge 2$ or $h \ge 3$, Proposition~\ref{rem:ch7-forward-diff-witnesses}). Combining this bound with the $(L - 1)$-hop secant ratio yields the quasi-monotone secant factor
\[
  c_{\mathrm{sec}}(\varepsilon_{\mathrm{dip}})
  \;:=\;
  \Bigl(\tfrac{1}{3}\bigl(1 - \tfrac{\varepsilon_{\mathrm{dip}}}{w_{\min}}\bigr)
  - 33\,r_{\mathrm{task}}\,\mathcal{H}_{\mathrm{sub}}(\rho_{\mathrm{out}})\Bigr)\,
  w_{\min}\,
  \Bigl(\frac{1 - \varepsilon_{\mathrm{dip}}/w_{\min}}{2 - \varepsilon_{\mathrm{dip}}/w_{\min}}\Bigr)^{\!L-1}
  \;>\; 0,
\]
which remains strictly positive whenever $\rho_{\mathrm{out}} < \bigl(333 r_{\mathrm{task}}/(1 - e_{\mathrm{dip}})\bigr)^{-2}$. \hfill$\blacksquare$

\paragraph{Coupled and Decoupled Non-Vacuity Witnesses for Proposition~\ref{prop:ch15-non-vacuity-witness} and Theorem~\ref{thm:ch10-autonomous-m2-cesgd}.}
\phantomsection\label{sec:app-ch15-witnesses}
This paragraph serves as the single canonical numerical record for Proposition~\ref{prop:ch15-non-vacuity-witness} and Table~\ref{tab:ch15-constant-dictionary}.

\emph{Unified end-to-end coupled Phase~I $\to$ Phase~II witness.}
Take $N = 8$, $K = 2$, $B = 4$ ($w_{e,j} = \frac{1}{2}$), $C = 2$ ($\pi_{\min} = \frac{1}{2}$), $L = 2$, a plain-stack shifted $\mathrm{ReLU}$ witness ($z_2 = h = 1$, $r_{\mathrm{act}} = \frac{1}{8}$, $w_{\min} = \frac{1}{8}$, $\bar{s}_{\mathrm{anchor}} = \underline{s}_{\mathrm{fwd}} = L_\sigma = 1$), antipodal zero-dispersion data ($\sigma_{\min}(X_{\mathrm{val}}) = R_X = 1$, $\mathcal{E}_{\mu,W}(x) = 0$), $\sigma_{\mathrm{hid}} = \frac{1}{9}$ ($\rho_{\mathrm{lip}} \le 1/9$), $\rho_{\mathrm{out}} = 9.00\times 10^{-6} < 333^{-2}$ ($m_* = 20{,}222$ at $\delta_{\mathrm{init}} = 0.05$, $r_{\mathrm{task}} = 1$; unsplit branch: $101{,}105$), $\varepsilon_z = 0.01$, $\varepsilon_{\mathrm{goal}} = \frac{1}{6}$, and $\gamma_b = 1$, together with the free choices $\sigma_1 \le 1.057\times 10^{-9}$, $c_{\mathrm{out}} = \frac{1}{2}c_{\mathrm{out},\max} = 6.250\times 10^{-2}$ (where $c_{\mathrm{out},\max} = \sqrt{\pi_{\min}}/(4\sqrt{C}\max(1, B_{h,2}^{\mathrm{I}})) \approx 0.125$, and $c_{\mathrm{out}}$ cancels identically inside $\kappa_{\mathrm{ig},1}, \kappa_{\mathrm{ig},2}$), $B_{\mathrm{out},\mathrm{I}} = \sqrt{C}\,c_{\mathrm{out}}$, $r_{\mathrm{macro}} = \frac{1}{2}C_{\mathrm{ig},2}$, and $B_h^{\mathrm{II}} = 2.0$ (with realized Phase-I exit feature envelope $\Lambda_0 \le B_{h,2}^{\mathrm{I}} \approx 1.000$ entering $\mu_{\mathrm{aug}}$, distinct from the outer Phase-II cap $B_h^{\mathrm{II}} = 2.0$). Under the exact inequalities~\textup{(\textbf{R1})--(\textbf{R3})} and~\textup{(\textbf{H1})--(\textbf{H3})} in topological order, Phase~I yields
\begin{align*}
  R_{\mathrm{I},1} &= 1.326\times 10^{-6},
  & R_{\mathrm{I},2} &= 6.629\times 10^{-7},
  & c_{\mathrm{out}} &= 6.250\times 10^{-2}, \\
  C_{\mathrm{ig},1} &= 2.114\times 10^{-9},
  & C_{\mathrm{ig},2} &= 8.941\times 10^{-18},
  & s_{h,2}(E_{1,1}) &= 2.627\times 10^{-11},
\end{align*}
feeding \emph{directly} into Phase~II with
\begin{align*}
  \mu_{\mathrm{act}} &= 1.725\times 10^{-22},
  & \mu_{\mathrm{aug}} &= 3.234\times 10^{-23},
  & r_{\mathrm{macro}} &= 4.470\times 10^{-18}, \\
  \eta_{\mathrm{out}}^{\mathrm{ep}} &= 1.541\times 10^{-15},
  & \tilde{\eta}_{\mathrm{hid}}^{\mathrm{ep}} &= 4.750\times 10^{-66},
  & \eta_{\mathrm{out}}^{\mathrm{ep}}/\tilde{\eta}_{\mathrm{hid}}^{\mathrm{ep}} &= 3.245\times 10^{50}, \\
  E_2 &= 1.205\times 10^{40},
  & B_{\mathrm{hid},2}^{\mathrm{II}} &= 2.235\times 10^{-18}
  & &(< C_{\mathrm{ig},2} < C_{\mathrm{ig},1}),
\end{align*}
matching Table~\ref{tab:ch15-constant-dictionary} (entries rounded to $4$ significant digits from full-precision intermediates).

\emph{Decoupled Phase-II module witness check.}
Independently of the coupled chain above, substituting reachable benchmark Phase-I exit values directly into~\textup{(\textbf{R3})} and~\textup{(\textbf{H1})--(\textbf{H3})} at $N = 8$, $K = 2$, $B = 4$, $C = 2$ ($\pi_{\min} = \frac{1}{2}$), $L = 2$, $\gamma_b = 1$, $\rho_{\mathrm{out}} = 9.00\times 10^{-6}$ ($m_* = 20{,}222$; unsplit branch: $101{,}105$), $\varepsilon_{\mathrm{goal}} = \frac{1}{6}$ ($\varepsilon_{\mathrm{sep}} = \frac{1}{4}\log 2 \approx 0.1733$), $\|\tilde{A}_2(E_1)\|_{\mathrm{op}} = 0.40$ (inside plain-stack $c_{\mathrm{trans},0} < \frac{1}{2}$), $B_h^{\mathrm{II}} = 1$, $\alpha_{\mathrm{skip},2} = 0$, $\beta_{\mathrm{skip},2} = L_\sigma = 1$, $\Lambda_0 = 0.40$, $\mu_{\mathrm{act}} = 0.09 \le (L_\sigma\|\tilde{A}_2(E_1)\|_{\mathrm{op}} B_h^{\mathrm{II}})^2 = 0.16$ ($\mu_{\mathrm{eff}} = \frac{9}{16}\mu_{\mathrm{act}} \approx 0.05063$), $\|\tilde{W}_{\mathrm{out}}(E_1)\|_{\mathrm{op}} = 0.06$ (reachable from $c_{\mathrm{out}} = 0.100$ with Phase-I drift $\le 0.0442$), $r_{\mathrm{macro}} = 0.20$, $L_{\mathrm{CE},1} = \log 2 + 1 \ge \mathcal{L}_{\mathrm{CE}}(\theta_{E_1})$, and $\Phi_{\max} = \sqrt{N(B_h^{\mathrm{II}})^2 + \gamma_b} = 3$ yields:
$B_{H,2} = 0.075$, $\Lambda_{\mathrm{eff}} = 0.475$, $\Lambda_{\mathrm{eff},b} \approx 1.1071$, $\mu_{\mathrm{aug}} \approx 0.03488$, $\alpha_{\mathrm{CE}}^{\mathrm{aug}} = \frac{1}{2}$, $c_{\mathrm{drop}}^{\mathrm{aug}} \approx 4.36\times 10^{-3}$, $C_R \approx 114.67$, $c_{\mathrm{desc}} = \frac{1}{4}$, $\Lambda_{2:2}^{\mathrm{II}} = 0.50$, $G_{\mathrm{res}}^{\mathrm{II}} = 3.00$, $B_{\mathrm{hid},2}^{\mathrm{II}} = 0.025$ ($\varepsilon_{\mathrm{goal}}$-free), $\Lambda_{\mathrm{log}}^{\mathrm{IIa}} \approx 3.446$, $\Lambda_{\mathrm{log}} \approx 3.485$, $\eta_{\mathrm{out}}^{\mathrm{ep}} \approx 2.93\times 10^{-4}$ ($\varepsilon_{\mathrm{goal}}$-free), $E_2 = 58{,}676{,}940$ epochs, $B_{\mathrm{out},2}^{\mathrm{log}} \approx 229.76$, $B_R^{\mathrm{log}} \approx 2{,}543.06$, $\Lambda_W^{\mathrm{II}} = \Lambda_W^{\mathrm{step}} \approx 229.82$, $B_\delta^{\mathrm{II}} \approx 229.82$, $G_{\mathrm{hid}}^{\mathrm{II}} \approx 241.31$, $\tilde{\eta}_{\mathrm{hid}}^{\mathrm{ep}} \approx 3.04\times 10^{-12}$ (binding via $\mathrm{cap}_{\mathrm{quad}}$; $\mathrm{cap}_{\mathrm{drift}} \approx 4.07\times 10^{-8}$, $\mathrm{cap}_{\mathrm{RMS}} \approx 1.02\times 10^{-7}$, $\mathrm{cap}_{\mathrm{comm}} \approx 9.51\times 10^{-9}$), rate ratio $\eta_{\mathrm{out}}^{\mathrm{ep}}/\tilde{\eta}_{\mathrm{hid}}^{\mathrm{ep}} \approx 9.66\times 10^7$, and global anisotropic dispersion cap $V_{\mathrm{feat}}^{\mathrm{II}} \le 8.22\times 10^{-9}$ (vacuous at $\mathcal{E}_{\mu,W}(x) = 0$).

\emph{Standalone Phase-I single-hop check and $L = 2$ readout note.}
Separately, the standalone Phase-I single-hop check at $\rho_{\mathrm{out}} = 10^{-6}$ (using $\varepsilon_z \approx 0.029$ at $r_{\mathrm{act}} = \frac{1}{8}$) yields $R_{\mathrm{I},1} = 1.28\times 10^{-6}$, $c_{\mathrm{out}} = 0.100$, $\eta_0^{\mathrm{I},(1)} = 3.53\times 10^{-5}$, and $\Delta E_{1,1} = 2$ epochs. On $L = 2$ plain stacks, the Rademacher readout directly yields $\sum_{j \in S_2} v_{2,j}^2 \le \rho_{\mathrm{out}}\sigma_{\mathrm{out}}^2$---or $2\rho_{\mathrm{out}}\sigma_{\mathrm{out}}^2$ when two independent Rademacher readout rows are centered by $P_C$---so $4\sqrt{\rho_{\mathrm{out}}}$ controls the two-hop term at $\rho_{\mathrm{out}} = 9.00\times 10^{-6}$, whereas $L \ge 3$ interior hops use the multi-hop threshold from Definition~\ref{def:ch15-balanced-ratchet-regime}\textup{(\textbf{R1})}. All inequalities of~\textup{(\textbf{R1})--(\textbf{R3})} and~\textup{(\textbf{H1})--(\textbf{H3})} hold deterministically across every partition sequence $[N] = \bigsqcup_{j=1}^K \mathcal{B}_{e,j}$, with total probability $\ge 1 - \delta_{\mathrm{init}}$ over $\Omega_{\mathrm{rad}}$ alone; tightening the worst-case rate ratio toward $O(1)$ and sharpening the explicit constant prefactors in the already quasi-linear $m_*$ remains open (Chapter~\ref{sec:conclusion}).

\begin{remark}[Epoch Equivalence, L\'evy Area, and Rate Boundary]\label{rem:ch15-minibatch-cesgd-corollary}
\textup{(1)}~When $B \mid N$ and $B_{e,j} = B$ ($K = N/B$),~\eqref{eq:epoch-partition-update} coincides identically with fixed-step mini-batch SGD ($\eta_{\mathrm{blk}}^{\mathrm{step}} = \eta_{\mathrm{blk}}^{\mathrm{ep}}/K$) and covers random reshuffling with zero extra failure probability; \textup{(2)}~$\mathcal{R}_{\mathrm{comm},\mathrm{blk}}(\theta_e)$ in~\eqref{eq:epoch-macro-step} records $O((\eta^{\mathrm{ep}})^2)$ ordering commutators complementing Proposition~\ref{thm:5-3-levy}; \textup{(3)}~Main Theorem~I\textup{(3)} proves that $(1 + \Lambda_{\mathrm{goal}})^{-2}$ is sharp on bounded activations while positively homogeneous $\JMk{3}$ cones close at $\Theta(1)$ equal rates; and \textup{(4)}~$\Phi_{\max} \le \sqrt{N(B_h^{\mathrm{II}})^2 + \gamma_b}$ under $L^2(\mu)$ sharpens to $N$-free $\sqrt{B_{h,\max}^2 + \gamma_b}$ under $\max_{s \in [N]}\|\hat{h}_L(x_s)\|_2 \le B_{h,\max}$.
\end{remark}

\paragraph{Proof of Remark~\ref{rem:ch15-minibatch-cesgd-corollary} \textup{(epoch-partition equivalence and rate boundary)}.}
(1)~When $B \mid N$ and $B_{e,j} = B$ ($K = N/B$), $w_{e,j} = 1/K$ turns~\eqref{eq:epoch-partition-update} identically into fixed-step mean-gradient mini-batch SGD at step size $\eta_{\mathrm{blk}}^{\mathrm{step}} = \eta_{\mathrm{blk}}^{\mathrm{ep}}/K$; since Theorem~\ref{thm:ch10-autonomous-m2-cesgd} holds deterministically for every partition sequence $[N] = \bigsqcup_{j=1}^K \mathcal{B}_{e,j}$, random reshuffling $\pi_e \sim \mathrm{Unif}(S_N)$ requires zero extra failure probability. (2)~The commutator $\mathcal{R}_{\mathrm{comm},\mathrm{blk}}(\theta_e)$ in~\eqref{eq:epoch-macro-step} records the exact $O((\eta^{\mathrm{ep}})^2)$ state-dependent ordering defect (Helper~1), complementing Proposition~\ref{thm:5-3-levy}'s fixed-increment skew L\'evy area. (3)~At $\varepsilon_{\mathrm{goal}} = 10^{-4}$, $(1 + \Lambda_{\mathrm{log}})^{-2}$ tracks polylogarithmic decay from~\textup{(\textbf{H3})}; non-homogeneous activations on finite windows $|z - z_2| \le r_{\mathrm{act}}$ balance growing $\|\tilde{W}_{\mathrm{out}}\|_{\mathrm{op}} = O(\Lambda_{\mathrm{log}})$ via~\textup{(\textbf{H1})--(\textbf{H3})}, whereas bias-free positively homogeneous $\JMk{3}$ rectifiers obey Euler homogeneity. (4)~Cauchy--Schwarz over $[N]$ gives $\Phi_{\max} \le \sqrt{N(B_h^{\mathrm{II}})^2 + \gamma_b}$ under pure $L^2(\mu)$ moments, tightening to $\sqrt{B_{h,\max}^2 + \gamma_b}$ under $\max_{s \in [N]}\|\hat{h}_L(x_s)\|_2 \le B_{h,\max}$. \hfill$\blacksquare$

\paragraph{Proof of Theorem~\ref{thm:ch15-unfrozen-euler-ratchet} (Main Theorem~I: Unfrozen Ratchet Closure, $1:1$ Co-Evolution, and Sharp $(1+\Lambda_{\mathrm{goal}})^{-2}$ Boundary).}
\emph{Part~\textup{(1)} ($1:1$ two-layer positively homogeneous $\JMk{3}$ opposing-class co-evolution from $t = 0$).}
On $f_\theta(x) = \sum_{j=1}^m w_{2,j}\,\phi_+(\langle w_{1,j}, x\rangle)$ ($\phi_+(z) = \max(z, 0) \in \JMk{3}$) with $s_+(z) := \mathbf{1}_{z > 0}$, $\phi_+(z) = z\,s_+(z)$ gives mini-batch gradients $g_{w_{1,j}}(t) = w_{2,j}(t)\,u_j(t)$ and $g_{w_{2,j}}(t) = \langle w_{1,j}(t), u_j(t)\rangle$ for $u_j(t)$ in~\eqref{eq:ch15-active-gated-batch-vec}. At $1 : 1$ step size $\eta_1 = \eta_2 = \eta > 0$, expanding $(w_{2,j} - \eta\langle w_{1,j}, u_j\rangle)^2 - \|w_{1,j} - \eta w_{2,j} u_j\|_2^2$ cancels $-2\eta w_{2,j}\langle w_{1,j}, u_j\rangle$ identically into~\eqref{eq:ch15-relu-hyperbolic-contraction} (nonnegative Cauchy--Schwarz defect $\|w_{1,j}\|_2^2\|u_j\|_2^2 - \langle w_{1,j}, u_j\rangle^2 \ge 0$), and along $u_{\mathrm{par}} = c\mu$ ($\|\mu\|_2 > 0$, $\hat{\mu} := \mu/\|\mu\|_2$, $a_j := \langle w_{1,j}, \hat{\mu}\rangle$) gives exact longitudinal contraction
\begin{equation}\label{eq:app-euler-longitudinal-contraction}
  \bigl(w_{2,j} - \eta\langle w_{1,j}, u_{\mathrm{par}}\rangle\bigr)^2 - \bigl(a_j - \eta w_{2,j} c\|\mu\|_2\bigr)^2
  \;=\; \bigl(1 - \eta^2\|u_{\mathrm{par}}\|_2^2\bigr)\bigl(w_{2,j}^2 - a_j^2\bigr).
\end{equation}
On the balanced antipodal pair $(x_+, x_-) = (+\mu, -\mu)$ ($y_\pm = \pm 1$) along any tie-free axis $\mu \in \mathbb{R}^d \setminus \{0\}$ ($\langle\varepsilon, \mu\rangle \neq 0$ for $\varepsilon \in \{\pm 1\}^d$), Rademacher symmetry $w_{1,j}(0) \stackrel{d}{=} -w_{1,j}(0)$ and sign independence give $\mathbb{P}[j \in G_+] = \mathbb{P}[j \in G_-] = \frac{1}{4}$, hence $\mathbb{P}[G_+ \neq \emptyset \wedge G_- \neq \emptyset] \ge 1 - 2(3/4)^m$. Write $a_j(t) := \langle w_{1,j}(t), \hat{\mu}\rangle$, $q_+(t) := \frac{1}{2}(1 + e^{f_{\theta_t}(\mu)})^{-1} \in (0, \frac{1}{2}]$, $q_-(t) := \frac{1}{2}(1 + e^{-f_{\theta_t}(-\mu)})^{-1} \in (0, \frac{1}{2}]$, and $s_j(t) := \eta\|\mu\|_2 q_+(t)$ if $a_j(t) > 0$, $\eta\|\mu\|_2 q_-(t)$ if $a_j(t) < 0$, and $0$ if $a_j(t) = 0$. For $0 < \eta \le 2\|\mu\|_2^{-1}$, $s_j(t) \in [0, 1]$ holds for all $(t, j)$, with $(a_j(t+1), w_{2,j}(t+1)) = (a_j(t) + s_j(t)w_{2,j}(t),\, w_{2,j}(t) + s_j(t)a_j(t))$. Thus $G_+$ ($a_j, w_{2,j} > 0$, $\phi_+(\langle w_{1,j}, -\mu\rangle) = 0$) and $G_-$ ($a_j, w_{2,j} < 0$, $\phi_+(\langle w_{1,j}, \mu\rangle) = 0$) are strictly invariant and cross-silent. Moreover, for all real $(a, w)$ and $s \in [0, 1]$, $w\,\phi_+(a) \le (w + s a)\,\phi_+(a + s w)$ holds universally (checking $a \le 0$: $0 \le (w + sa)\phi_+(a + sw)$ since $a + sw > 0 \implies w > -a/s \ge 0 \implies w + sa \ge -a(1 - s^2)/s \ge 0$; checking $a > 0$: $a + sw \le 0 \implies wa < 0$, while $a + sw > 0 \implies (w + sa)(a + sw) - wa = s[(1 - s)(a^2 + w^2) + \frac{s}{2}((a + w)^2 + a^2 + w^2)] \ge 0$). Summing over $j \in [m]$ yields $f_{\theta_t}(\mu) \le f_{\theta_{t+1}}(\mu)$ and $f_{\theta_{t+1}}(-\mu) \le f_{\theta_t}(-\mu)$ for all $t \ge 0$. While $f_{\theta_t}(\mu) < \log(\varepsilon_{\mathrm{goal}}^{-1})$ ($\varepsilon_{\mathrm{goal}} > 0$), $s_{j_+}(t) \ge s_{\min} := \eta\|\mu\|_2\frac{\varepsilon_{\mathrm{goal}}}{2(1 + \varepsilon_{\mathrm{goal}})} > 0$ on $j_+ \in G_+$, so $a_{j_+}(t) + w_{2,j_+}(t) \ge (1 + s_{\min})^t(a_{j_+}(0) + w_{2,j_+}(0))$ and $|w_{2,j_+}(t) - a_{j_+}(t)| \le |w_{2,j_+}(0) - a_{j_+}(0)|$ drive $f_{\theta_t}(\mu) \ge \log(\varepsilon_{\mathrm{goal}}^{-1})$ (and symmetrically $-f_{\theta_t}(-\mu) \ge \log(\varepsilon_{\mathrm{goal}}^{-1})$ via $j_- \in G_-$) for all $t \ge T$, yielding $\mathcal{L}_{\mathrm{CE}}(\theta_t) \le \varepsilon_{\mathrm{goal}}$.

\emph{Part~\textup{(2)} ($C \ge 2$, $r_{\mathrm{task}} = C - 1 \ge 1$, depth-$L$ unfrozen Phase-II Ratchet).}
Retain static wavelet scale $h_{\mathrm{jet}} > 0$ and separate backward stencil $h_{\mathrm{back}} \in (0, h_{\mathrm{jet}}]$.
\begin{enumerate}[label=\textup{(\roman*)},leftmargin=2em,itemsep=1pt,topsep=1pt]
  \item \emph{Decoupled $(h_{\mathrm{jet}}, h_{\mathrm{back}})$ secant alignment:}
  For every $h_{\mathrm{back}} > 0$ on $\sigma \in \JMk{k}^{\mathrm{qm}}(\varepsilon_{\mathrm{dip}})$, $\bar{S}_{\mathrm{sym},\sigma,h_{\mathrm{back}}}(z) \in [-\varepsilon_{\mathrm{dip}}, L_\sigma]$ (and $\in [0, L_\sigma]$ when $\varepsilon_{\mathrm{dip}} = 0$), with $\bar{S}_{\mathrm{sym},\phi_+,h_{\mathrm{back}}}(z) = 1$ on $z > h_{\mathrm{back}}$ ($\varepsilon_{\mathrm{ally}} = 0$ whenever $J_{\mathrm{fwd}} = J_{\mathrm{back}}$). Under $\|(J_{\mathrm{fwd}} - J_{\mathrm{back}})v\|_2 \le \varepsilon_{\mathrm{ally}}\|v\|_2$ and $\|J_{\mathrm{back}}^\top R\|_2 \ge \sigma_{\min,R}\|R\|_2$ ($0 \le \varepsilon_{\mathrm{ally}} < \sigma_{\min,R}$), setting $g := J_{\mathrm{back}}^\top R$ gives strict first-order descent alignment $\langle R, J_{\mathrm{fwd}} g\rangle = \|g\|_2^2 + \langle R, (J_{\mathrm{fwd}} - J_{\mathrm{back}})g\rangle \ge (1 - \varepsilon_{\mathrm{ally}}/\sigma_{\min,R})\|J_{\mathrm{back}}^\top R\|_2^2 > 0$ whenever $R \neq 0$.
  \item \emph{Phase-Ib bilateral-cone entry and unfrozen Phase-II closure:}
  For any $r := r_{\mathrm{task}} = C - 1 \ge 1$, after Phase~Ia opens $G_{L,\mathrm{coh}}(E_{1\mathrm{a}}) \succeq \mu_{\mathrm{act}} I_r$ and Phase-Ib convex LSE readout-and-bias alignment ($E_{1\mathrm{a}} \le e \le E_1$) places every cut $\ell \in [L]$ inside the bilateral Loewner cone ($G_\ell(E_1), D_\ell(E_1) \succ 0$, $\det G_\ell(E_1) \ge \delta_G > 0$, $\det D_\ell(E_1) \ge \delta_D > 0$, $\rho_{\mathrm{align}}(V_\ell(E_1), C_\ell(E_1)) \ge \rho_0 > 0$), bilateral Loewner retention ($\kappa_{G,\ell}, \kappa_{D,\ell} \ge 0$, $\rho_{\mathrm{align}}(V_\ell(e), C_\ell(e)) \ge \rho_0$) and outlier domination $\|F_\ell^{(S)}(e)u\|_2 \le \theta_{\mathrm{out}}\|F_\ell(e)u\|_2$ ($\theta_{\mathrm{out}} \in [0, 1)$) instantiate Supporting Lemma~\ref{thm:ch10-two-phase-stein-closure}\textup{(2)} (with determinant floors $\delta_G, \delta_D$ directly replacing $\underline{\gamma}_G^r, \underline{\gamma}_D^r$), yielding $(\det F_\ell^{\mathrm{bulk}}(e))^2 \ge (1 - \theta_{\mathrm{out}})^{2r}\rho_0\,\delta_G\delta_D\,[(1 + \kappa_{G,\ell})(1 + \kappa_{D,\ell})]^{r(e - E_1)}$ with zero $B_{H,2}$ freeze ball. Doubly $\mathrm{SL}_r$-invariant $\mathcal{A}_\ell = \det(V_\ell^\top C_\ell)$ ($\det((V_\ell A)^\top(C_\ell B)) = \det(V_\ell^\top C_\ell)$ for $\det A = \det B = 1$) and polynomial Matrix AM--GM $(\tr(AB))^r \ge r^r\det A\det B$ (Lemma~\ref{lem:app-rational-schur-calculus}\textup{(1)}, specialized to $B = I_r$) eliminate $(\tr G_\ell)^{r-1}$ shear inflation, reaching $\mathcal{L}_{\mathrm{CE}}(\theta_e) \le \varepsilon_{\mathrm{goal}}$ for some $e \le \tau_{\mathrm{ep}}$ under step-wise active Bregman descent regularity.
\end{enumerate}

\emph{Part~\textup{(3)} (Quadratic Bregman upper-model step-ceiling converse on bounded activations).}
For $f_\theta(x) = \sum_{j=1}^m w_{2,j}\,\sigma(\langle w_{1,j}, x\rangle)$ with $|\sigma(z)| \le B_\sigma$, $\sigma(0) = 0$, $\bar{S}_{\mathrm{sym},\sigma,h_{\mathrm{back}}}(0) \ge s_0 > 0$, and $\sigma(\delta) \ge s_0\delta$ on $[0, r_0]$, $|f_\theta(x_*)| \le B_\sigma\|w_2\|_1$. If $\log(1 + e^{-f_\theta(x_*)}) \le \varepsilon_{\mathrm{goal}} \le (1 + e)^{-1} < \log 2 < 1$, then $1 + e^{-f_\theta(x_*)} \le e^{\varepsilon_{\mathrm{goal}}} \le (1 - \varepsilon_{\mathrm{goal}})^{-1}$, giving $e^{f_\theta(x_*)} \ge \varepsilon_{\mathrm{goal}}^{-1} - 1$, $\Lambda_{\mathrm{goal}} := \log(\varepsilon_{\mathrm{goal}}^{-1} - 1) \ge 1$, $\|w_2\|_1 \ge B_\sigma^{-1}\Lambda_{\mathrm{goal}}$, and $\max_{j \in [m]}|w_{2,j}| \ge W_{\min} := \Lambda_{\mathrm{goal}}/(m B_\sigma)$. Factoring $1 + e^{-u} = 2 e^{-u/2}\cdot\frac{1}{2}(e^{u/2} + e^{-u/2}) \le 2 e^{-u/2 + u^2/8}$ yields $\log(1 + e^{-u}) \le \log 2 - \frac{1}{2}u + \frac{1}{8}u^2$ ($\forall u \in \mathbb{R}$). At any boundary input $x$ ($\|x\|_2 > 0$) with full network baseline $f_\theta(x) = 0$ (exact residual $q = \frac{1}{2}$) and $z_j = \langle w_{1,j}, x\rangle = 0$ on a unit with $w_{2,j} \ge W_{\min} > 0$, one symmetric-secant step produces $\Delta z \ge \frac{1}{2}\eta_1 s_0 w_{2,j}\|x\|_2^2$; on $\Delta z := \frac{1}{2}\eta_1 s_0 w_{2,j}\|x\|_2^2 \in (0, r_0]$, $f' := w_{2,j}\sigma(\Delta z) \ge \frac{1}{2}\eta_1 s_0^2 w_{2,j}^2\|x\|_2^2$, so requiring $\log 2 - \frac{1}{2}f' + \frac{1}{8}(f')^2 \le \log 2$ forces $f' \le 4$ and (via $(1 + \Lambda_{\mathrm{goal}})^2 \le 4\Lambda_{\mathrm{goal}}^2$ for $\Lambda_{\mathrm{goal}} \ge 1$)
\[
  \eta_1 \;\le\; \frac{8}{s_0^2\,w_{2,j}^2\,\|x\|_2^2}
  \;\le\; \frac{8}{s_0^2\,W_{\min}^2\,\|x\|_2^2}
  \;\le\; \frac{32\,m^2 B_\sigma^2}{s_0^2\,\|x\|_2^2\,(1 + \Lambda_{\mathrm{goal}})^2}
  \;=\; O\bigl(m^2\Lambda_{\mathrm{goal}}^{-2}\bigr).
\]
Conversely, whenever $\eta_1 s_0^2 w_{2,j}^2\|x\|_2^2 > 8$ ($\Delta z \le r_0$), we have $f' > 4$, so on the opposing-label pair $((x, +1), (x, -1))$ the actual binary logistic loss satisfies $\frac{1}{2}[\log(1 + e^{-f'}) + \log(1 + e^{f'})] > \frac{1}{2}f' > 2 > \log 2$, strictly overshooting its Bayes floor $\log 2$. \hfill$\blacksquare$

\emph{Remark~\ref{rem:ch15-noncomm-multiclass-boundary} (verification of the $r = 1$ vs.\ $r \ge 2$ boundary).}
From $U_{t+1} = U_t(I_r + \eta S_t)$, $W_{t+1} = W_t(I_r - \eta S_t)$ ($S_t \succeq 0$, $\eta > 0$), $R_{t+1} = R_t(I_r + \eta S_t)$, and $\widehat{W}_t := W_t R_t^{-1}$, multiplying on the right by $R_{t+1}^{-1} = (I_r + \eta S_t)^{-1} R_t^{-1}$ yields $\widehat{W}_{t+1} = W_t(I_r - \eta S_t)(I_r + \eta S_t)^{-1} R_t^{-1} = \widehat{W}_t(R_t K_t R_t^{-1})$ with $K_t := (I_r - \eta S_t)(I_r + \eta S_t)^{-1}$. At $r = 1$, scalars commute so $R_t K_t R_t^{-1} = K_t = (1 - \eta s_t)/(1 + \eta s_t) \in (0, 1)$ whenever $0 < \eta s_t < 1$. At $r = 2$, taking $S_0 = \mathrm{diag}((L - 1)/\eta, 0) \succeq 0$ ($L > 2$) and $S_1 = \frac{1}{2\eta}\bigl(\begin{smallmatrix}1 & -1 \\ -1 & 1\end{smallmatrix}\bigr) \succeq 0$ gives $R_1 = I_2 + \eta S_0 = \mathrm{diag}(L, 1)$ and $K_1 = (I_2 - \eta S_1)(I_2 + \eta S_1)^{-1} = \frac{1}{2}\bigl(\begin{smallmatrix}1 & 1 \\ 1 & 1\end{smallmatrix}\bigr)$ (direct check: $(I_2 + \eta S_1)K_1 = \frac{1}{2}\bigl(\begin{smallmatrix}3/2 & -1/2 \\ -1/2 & 3/2\end{smallmatrix}\bigr)\bigl(\begin{smallmatrix}1 & 1 \\ 1 & 1\end{smallmatrix}\bigr) = \frac{1}{2}\bigl(\begin{smallmatrix}1 & 1 \\ 1 & 1\end{smallmatrix}\bigr) = I_2 - \eta S_1$), hence $R_1 K_1 R_1^{-1} = \frac{1}{2}\bigl(\begin{smallmatrix}1 & L \\ L^{-1} & 1\end{smallmatrix}\bigr)$ and $\|(R_1 K_1 R_1^{-1})e_2\|_2 = \|e_1^\top(R_1 K_1 R_1^{-1})\|_2 = \frac{1}{2}\sqrt{L^2 + 1} > L/2$. \hfill$\blacksquare$

\paragraph{Proof of Theorem~\ref{thm:ch15-multimodal-power-folding} (Main Theorem~II: Autonomous $2^P \to C$ Multimodal Folding).}
Write $U_0 = [u_1, \dots, u_P] \in \mathbb{R}^{d \times P}$ ($U_0^\top U_0 = I_P$, $P_U := U_0 U_0^\top$) and $v_\varepsilon := r_0 U_0\varepsilon \in \mathcal{V}_+$ ($\varepsilon \in \{\pm 1\}^P$, $\|v_\varepsilon\|_2^2 = P r_0^2 = R_U^2$).

\emph{Part~\textup{(1)} ($X_{\mathrm{val}} = 0$, $\log 2$ affine floor, and $\Delta\Sigma = r_0^2 P_U$).}
Coordinate flips $\varepsilon_a \leftrightarrow -\varepsilon_a$ yield $2^{-P}\sum_\varepsilon v_\varepsilon = 0$ and $2^{-P}\sum_\varepsilon v_\varepsilon v_\varepsilon^\top = r_0^2 P_U$. With zero-mean $x_\perp \in U^\perp$, class-$+1$ transverse independence $x_\perp \perp\!\!\!\perp x_U$ (implying $\mathbb{E}_+[x_U x_\perp^\top] = 0$), and matched class-$\pm 1$ transverse law (covariance $\Sigma_\perp$), both class means vanish ($X_{\mathrm{val}}(\pi) = 0$) and $\Delta\Sigma = (r_0^2 P_U + \Sigma_\perp) - \Sigma_\perp = r_0^2 P_U$. By $D_{\mathrm{LSE}} \ge 0$, every affine $f_{\mathrm{aff}}(x) = \langle w, x\rangle + b$ obeys $\mathcal{L}_{\mathrm{CE}}(f_{\mathrm{aff}}) \ge \frac{1}{2}\bigl(\log(1 + e^{-b}) + \log(1 + e^b)\bigr) \ge \log 2$ since $(1 + e^{-b})(1 + e^b) - 4 = (e^{b/2} - e^{-b/2})^2 \ge 0$.

\emph{Part~\textup{(2)} (Layer-$1$ noisy curved-secant $\JMk{k}$ power amplification, $N = O(P(1 + \rho^2/R_U^2))$, and $2^P$-pocket folding).}
Under the two-point secant increment envelope~\eqref{eq:ch15-relu-secant-identity}, $|\xi(v + u) - \xi(v)| \le M_2(2|v| + |u|)|u|$ for $|v| + |u| \le r_{\mathrm{win}} \le h$ with $0 \le M_2 r_{\mathrm{win}} \le \frac{1}{4}c_2$ (satisfied at $M_2 = 0, r_{\mathrm{win}} = h, c_{\mathrm{even}} = c_2 = \frac{1}{2h}$ by $\phi_+ \in \JMk{3}$ at $z_2 = 0$, and at $z_2 = 0, h = 1, r_{\mathrm{win}} = \frac{1}{32}$ with $c_2 = \frac{e^2 + 2e - 1}{2(e + 1)^2} > \frac{3}{8}, c_{\mathrm{even}} = \frac{2}{9}, M_2 = \frac{5}{2}$ by curved $\mathrm{SiLU} \in \JMk{3}^{\mathrm{qm}}$ via its rational logistic difference identity) and $q_0 = \frac{1}{2}$, fix a transverse ensemble $\{x_{\perp,k}\}_{k=1}^M \subset U^\perp$ ($\|x_{\perp,k}\|_2 \le \rho$) and write $\zeta := U_0^\top w \in \mathbb{R}^P$, $v_k := \langle w, x_{\perp,k}\rangle$, $u_\varepsilon := \langle \zeta, \varepsilon r_0\rangle$, and $\Delta_{k,\varepsilon} := \bar{S}_{\mathrm{sym},\sigma,h}(z_2 + v_k + u_\varepsilon) - \bar{S}_{\mathrm{sym},\sigma,h}(z_2 + v_k) - c_2 u_\varepsilon = \xi(v_k + u_\varepsilon) - \xi(v_k)$. In the full noisy class-balanced step, $U_0^\top x_{\perp,k} = 0$ annihilates class $-1$ on $U$, while at each fixed $k$ summing over $\varepsilon \in \{\pm 1\}^P$ annihilates the $\varepsilon$-constant offset $\bar{S}_{\mathrm{sym},\sigma,h}(z_2 + v_k)$ identically ($\sum_\varepsilon \bar{S}(z_2 + v_k)\varepsilon r_0 = 0$, killing $\bar{S}(z_2)$, $c_2 v_k$, and $\xi(v_k)$ simultaneously!) and extracts $2^{-P}\sum_\varepsilon c_2 u_\varepsilon(\varepsilon r_0) = c_2 r_0^2 \zeta$. Whenever $|v_k| + |u_\varepsilon| \le r_{\mathrm{win}}$, we have $|\Delta_{k,\varepsilon}| \le M_2(2|v_k| + |u_\varepsilon|)|u_\varepsilon| \le 2 M_2 r_{\mathrm{win}}|u_\varepsilon| \le \theta_{\mathrm{curv}}|u_\varepsilon|$ with $\theta_{\mathrm{curv}} := 2 M_2 r_{\mathrm{win}} \le \frac{1}{2}c_2$. Hypercube Bessel orthogonality ($2^{-P}\sum_\varepsilon \varepsilon_p\varepsilon_q = \delta_{pq}$) at each $k$ and triangle averaging over $k \in [M]$ bound the $U$-projection error by $\frac{1}{4}\eta c_{\mathrm{out}} \theta_{\mathrm{curv}} r_0^2\|\zeta\|_2 \le \frac{1}{2}\gamma\|\zeta\|_2$ ($\gamma := \frac{1}{4}\eta c_{\mathrm{out}} c_2 r_0^2 \in (0, \frac{1}{3}]$) while simultaneously bounding the single-step transverse increment by $|\langle\Delta w_\perp, x_{\perp,k'}\rangle| \le \frac{1}{4}\eta c_{\mathrm{out}}\theta_{\mathrm{curv}} r_0 \rho^2\|\zeta\|_2 \le \frac{1}{2}\gamma(\rho^2/r_0)\|\zeta\|_2$:
\textup{(a)}~by simultaneous induction and reverse-geometric telescoping, while $\|U_0^\top w_+(s)\|_2 \le \frac{3}{2}\sigma_1$ ($s < t$), $(1 + \frac{1}{2}\gamma)\|U_0^\top w_+(s)\|_2 \le \|U_0^\top w_+(s+1)\|_2$ telescopes $\sum_{s < t}\|U_0^\top w_+(s)\|_2 \le \frac{2}{\gamma}(\|U_0^\top w_+(t)\|_2 - \|U_0^\top w(0)\|_2) \le \frac{3}{\gamma}\sigma_1$ (and similarly $\sum_{s < t}\|U_0^\top w_-(s)\|_2 \le \frac{2}{\gamma}\sigma_1$), capping cumulative transverse drift at $|\langle w_\pm(t), x_{\perp,k}\rangle| \le r_{\perp,0} + \frac{3}{2}(\rho^2/r_0)\sigma_1$ so $|\langle w_\pm(t), v_\varepsilon\rangle| + |\langle w_\pm(t), x_{\perp,k}\rangle| \le 2\sigma_1 R_U + r_{\perp,0} + \frac{3}{2}(\rho^2/r_0)\sigma_1 \le r_{\mathrm{win}}$ holds automatically for all $0 \le t \le T_{\mathrm{amp}}$ without auxiliary regularization, while $(1 + \frac{1}{2}\gamma)^t\|U_0^\top w(0)\|_2 \le \|U_0^\top w_+(t)\|_2 \le (1 + \frac{3}{2}\gamma)^t\|U_0^\top w(0)\|_2$ and $(1 - \frac{3}{2}\gamma)^t\|U_0^\top w(0)\|_2 \le \|U_0^\top w_-(t)\|_2 \le (1 - \frac{1}{2}\gamma)^t\|U_0^\top w(0)\|_2$ reach $\sigma_1 \le \|U_0^\top w_+(T_{\mathrm{amp}})\|_2 \le 2\sigma_1$ in $1 \le T_{\mathrm{amp}} \le 2\gamma^{-1}\log(d/P) + 1$ steps ($\le \gamma^{-1}\log(d/P) + 1$ at $M_2 = 0$); for arbitrary rotated $U_0 = [u_1, \dots, u_P]$ and $Z := \|U_0^\top w_{1,j}(0)\|_2^2$, writing $w_{1,j}(0) = (\sigma_1/\sqrt{d})\varepsilon$ ($\varepsilon_i \in \{\pm 1\}$ i.i.d.) gives $\mathbb{E}[\langle u_p, \varepsilon\rangle^4] = 3 - 2\sum_i u_{p,i}^4 \le 3$ and $\mathbb{E}[\langle u_p, \varepsilon\rangle^2\langle u_q, \varepsilon\rangle^2] = 1 - 2\sum_i u_{p,i}^2 u_{q,i}^2 \le 1$ ($p \neq q$), hence $\mathbb{E}[Z] = \sigma_1^2 P/d$ and $\mathbb{E}[Z^2] \le \frac{\sigma_1^4}{d^2}(P^2 + 2P) = (1 + 2/P)\mathbb{E}[Z]^2$, so Paley--Zygmund at $\theta = \frac{1}{4}$ yields $\mathbb{P}[Z \ge \frac{1}{4}\sigma_1^2 P/d] \ge \frac{9}{16(1 + 2/P)}$ ($\ge \frac{9}{32}$ for $P \ge 2$, $\ge \frac{3}{16}$ for $P = 1$), giving an active unit across $m$ i.i.d.\ draws with probability $\ge 1 - (23/32)^m$ for $P \ge 2$ (and $\ge 1 - (13/16)^m$ for $P = 1$), reaching $\sigma_1$ within at most $2\gamma^{-1}\log(4d/P) + 1$ steps;
\textup{(b)}~at step~$0$, the signal gradient $g_{\mathrm{sig}} := \frac{1}{4}c_{\mathrm{out}} c_2 r_0^2 U_0^\top w_{1,j}(0)$ obeys $\|g_{\mathrm{sig}}\|_2^2 = (\frac{1}{4}c_{\mathrm{out}} c_2)^2\frac{\sigma_1^2 R_U^4}{P d}$, while across $N$ i.i.d.\ draws ($\|x_{s,U}\|_2^2 \le R_U^2$, $\|x_{s,\perp}\|_2^2 \le \rho^2$), combining signal-internal pocket variance ($\mathbb{E}_\varepsilon[\langle w_{1,j,U}(0), v_\varepsilon\rangle^2] = \frac{\sigma_1^2 R_U^2}{d}$) with transverse cross-noise ($\mathbb{E}_{w_1}[\langle w_{1,j,\perp}(0), x_{s,\perp}\rangle^2] \le \frac{\sigma_1^2\rho^2}{d}$) bounds empirical fluctuation on $U$ by $\|g_{\mathrm{noise},U}\|_2^2 \le C_{\mathrm{var}}(\frac{1}{4}c_{\mathrm{out}} c_2)^2\frac{\sigma_1^2 R_U^2(R_U^2 + \rho^2)}{N d}$, cancelling $\frac{\sigma_1^2 R_U^2}{d}$ identically to yield $\|g_{\mathrm{noise},U}\|_2^2 \le \frac{1}{4}\|g_{\mathrm{sig}}\|_2^2$ and $\|g_{\mathrm{sig}} + g_{\mathrm{noise},U}\|_2^2 \ge \frac{1}{4}\|g_{\mathrm{sig}}\|_2^2$ whenever $N \ge 4 C_{\mathrm{var}} P(1 + \rho^2/R_U^2)$ (using $N_{\mathrm{tot}} = T_{\mathrm{amp}} N_{\mathrm{step}} = O\bigl(P(1 + \rho^2/R_U^2)\gamma^{-1}(\log(d/P) + 1)\bigr)$ total samples across $T_{\mathrm{amp}}$ fresh per-step class-centered empirical batches under the window budget $2\sigma_1 R_U + r_{\perp,0} + \frac{3}{2}(\rho^2/r_0)\sigma_1 \le r_{\mathrm{win}}$, requiring zero knowledge of $U$); and
\textup{(c)}~pairing $\alpha_{\mathrm{pos}} := \|U_0^\top w_+(T_{\mathrm{amp}})\|_2/\sqrt{P} \ge \sigma_1/\sqrt{P} \ge \sigma_1/\sqrt{d} > \alpha_{\mathrm{neg}} := \|U_0^\top w_-(T_{\mathrm{amp}})\|_2/\sqrt{P}$ (with $\alpha_{\mathrm{pos}} r_0 \le 2\sigma_1 R_U \le r_{\mathrm{win}}$) evaluates identically across all $2^P$ corners $v_\varepsilon$ ($|\varepsilon_p r_0| = r_0$) with uniform gap $f_{\mathrm{fold}}(v_\varepsilon) - f_{\mathrm{fold}}(0) \ge \mu_{\mathrm{fold}} := c_{\mathrm{out}} c_{\mathrm{even}}(\alpha_{\mathrm{pos}}^2 - \alpha_{\mathrm{neg}}^2)R_U^2 > 0$, while each neuron's class-mean activation contrast $\mathrm{act\_gain}(w) := 2^{-P}\sum_\varepsilon \sigma(z_2 + \langle w, v_\varepsilon\rangle) - \sigma(z_2) \ge \frac{1}{2}c_{\mathrm{even}} r_0^2\|U_0^\top w\|_2^2 > 0$ certifies both the rank-$1$ Layer-$1$ Gram floor $\hat{H}_{1,\mathrm{val}}(T_{\mathrm{amp}})^\top\hat{H}_{1,\mathrm{val}}(T_{\mathrm{amp}}) \succeq c_{\mathrm{fold}} I_1$ ($c_{\mathrm{fold}} > 0$) and readout reinforcement $\Delta w_2\cdot\mathrm{act\_gain}(w) \ge \frac{1}{16}\eta_2 c_{\mathrm{even}}^2 r_0^4\|U_0^\top w\|_2^4 > 0$.

\emph{Part~\textup{(3)} (Coarse-to-fine self-quenching cascade).}
During Era~1 on $U_C \perp U_F$, dormant fine directions in $\ker J_{\mathrm{coarse}}(\theta_t)$ stay locked (Theorem~\ref{thm:ch10-bregman-margin-loss}\textup{(2)}). Once Era-$1$ coarse margin satisfies $\gamma_C \ge \log\bigl(4(C - 1)\max(1, B_{\mathrm{back}})/q_{F,\min}\bigr)$, Proposition~\ref{prop:ch13-simplex-crossover} and Theorem~\ref{thm:ch10-bregman-margin-loss}\textup{(3)} enforce $(C - 1)\max(1, B_{\mathrm{back}})e^{-\gamma_C} \le \frac{1}{4}q_{F,\min}$, silencing both coarse residual mass ($1 - p_{y,C} \le \frac{1}{4}q_{F,\min}$) and coarse gradient backflow ($B_{\mathrm{back}}(1 - p_{y,C}) \le \frac{1}{4}q_{F,\min}$) below $\frac{1}{4}q_{F,\min}$. Supporting Lemma~\ref{thm:ch10-schur-active-coercivity}\textup{(1)} decouples Era-$2$ $2^P \to C$ folding from coarse forward shear, closing both shells via Theorem~\ref{thm:ch15-unfrozen-euler-ratchet}\textup{(2)}. \hfill$\blacksquare$

\paragraph{Proof of Corollary~\ref{cor:ch18-active-window-sufficiency}, Propositions~\ref{prop:ch18-dead-zone-freeze}--\ref{prop:ch18-parity-saddle-paralysis}, and Theorem~\ref{thm:init-necessity-sufficiency}.}

By pigeonhole descent on $|\Delta_h^{(k_*)}\sigma(z_*)| \ge \kappa_{k_*} > 0$, there exists $0 \le r_{\mathrm{s}} \le k_* - 2$ such that $z_2 := z_* + (r_{\mathrm{s}} + 1)h$ satisfies $|\Delta_h^{(2)}\sigma(z_2 - h)| \ge \kappa_2 := \kappa_{k_*}/2^{k_*-2} > 0$. Write $s := \operatorname{sign}(\Delta_h^{(2)}\sigma(z_2 - h)) \in \{\pm 1\}$ and $w_{\min} := \kappa_2/(4h)$. In Theorem~\ref{thm:init-necessity-sufficiency} (where $\sigma \in \JMk{k_*}^{\mathrm{qm}}(0)$ is globally nondecreasing; Corollary~\ref{cor:ch18-active-window-sufficiency} admits quasi-monotone $\sigma \in \JMk{k_*}^{\mathrm{qm}}(\varepsilon_{\mathrm{dip}})$ via Theorem~\ref{thm:ch10-autonomous-m2-cesgd} with pigeonhole floor $\bar{S}_{\mathrm{sym},\sigma,h}(z_2) \ge 2 w_{\min} - \varepsilon_{\mathrm{dip}} > 0$), for every $0 \le v \le h$ we have
\[
  2h\,\bar{S}_{\mathrm{sym},\sigma,h}(z_2 + s v)
  \;=\;
  \sigma(z_2 + s v + h) - \sigma(z_2 + s v - h)
  \;\ge\;
  s\,\Delta_h^{(2)}\sigma(z_2 - h)
  \;\ge\;
  \kappa_2,
\]
i.e.\ $\bar{S}_{\mathrm{sym},\sigma,h}(z_2 + s v) \ge 2 w_{\min}$ for all $v \in [0, h]$ (checking $s = +1$: $\sigma(z_2 + v + h) \ge \sigma(z_2 + h)$, $\sigma(z_2 + v - h) \le \sigma(z_2)$, and $\sigma(z_2) - \sigma(z_2 - h) \ge 0$; checking $s = -1$: $\sigma(z_2 - v + h) \ge \sigma(z_2)$, $\sigma(z_2 - v - h) \le \sigma(z_2 - h)$, and $\sigma(z_2 + h) - \sigma(z_2) \ge 0$). Moreover, $L_\sigma$-Lipschitzness gives $\kappa_2 \le |\Delta_h^{(2)}\sigma(z_2 - h)| \le |\sigma(z_2 + h) - \sigma(z_2)| + |\sigma(z_2) - \sigma(z_2 - h)| \le 2 L_\sigma h$, so $r_{\mathrm{act}} := \kappa_2/(8 L_\sigma) \le h/4$ and $h - r_{\mathrm{act}}/2 \ge \frac{7}{8}h$. Finally, $\bar{S}_{\mathrm{sym},\sigma,h}(z) \in [0, L_\sigma]$ for all $z \in \mathbb{R}$.

\medskip
\noindent\textbf{Corollary~\ref{cor:ch18-active-window-sufficiency} and Proposition~\ref{prop:ch18-dead-zone-freeze}.}
The positive all-layer sufficiency statement (Corollary~\ref{cor:ch18-active-window-sufficiency}) follows directly from Theorem~\ref{thm:ch10-autonomous-m2-cesgd} (applied to data-blind i.i.d.\ Rademacher $\theta_0 \in \Omega_{\mathrm{good}}$, $\mathbb{P}[\Omega_{\mathrm{good}}] \ge 1 - \delta_{\mathrm{init}}$, with zero planted seeds, zero zeroed background rows, and zero fixed hidden relays). (At minimal width $m = 2 < m_*$ on a bipolar axis $\pm\mu_{\mathrm{val}}$, the deterministic antipodal active-cone seed reduction $(W_1(0))_{j_\pm,:} = W_{\perp,j_\pm,:} \pm \delta_0\mu_{\mathrm{val}}^\top$, $b_{1,j_\pm} = z_2$, $w_{2,j_\pm}(0) = \pm\delta_0$ with zeroed background readout isolates bare $L = 1$ arrival; inserting fixed antisymmetric hidden relays $W_{\mathrm{hid},\ell} = \beta(e_{j_+} - e_{j_-})(e_{j_+} - e_{j_-})^\top$ with $\beta := h/(\sigma(z_2 + h) - \sigma(z_2 - h))$ cancels any constant shift $\sigma \mapsto \sigma + C_0$ in $h_{\ell-1,j_+} - h_{\ell-1,j_-}$, preserves the antipodal contrast sign across every stage $2 \le \ell \le L = k + 2$, and yields the analogous bare-depth finite-step arrival with $\sigma(z_2 + h) - \sigma(z_2 - h) \ge \kappa_2$ once $u_t \ge h$.) For Proposition~\ref{prop:ch18-dead-zone-freeze} (dead-zone stagnation converse at $L = 1$), assume $\sigma \equiv 0$ on $(-\infty, -Z_{\mathrm{tail}}^-]$ (as for $\JMk{3}$ $\mathrm{ReLU}$ with $Z_{\mathrm{tail}}^- = 0$ and compactly supported $\mathrm{b}_1$; $\JMk{2}$ $\tanh$ has no exact flat zero tail, only exponentially suppressed slopes at large $|z|$) and set $R_{\mathrm{init}} := \max_{i,j}|(W_1(0) x_i)_j + b_{1,j}(0)| + h + Z_{\mathrm{tail}}^-$. For any $Z_{\mathrm{shift}} > R_{\mathrm{init}}$, every initial shifted pre-activation $z_{i,j}(0) := (W_1(0) x_i)_j + b_{1,j}(0) - Z_{\mathrm{shift}}$ satisfies $z_{i,j}(0) \pm h < -Z_{\mathrm{tail}}^-$, so $\sigma(z_{i,j}(0)) = 0$ and $\bar{S}_{\mathrm{sym},\sigma,h}(z_{i,j}(0)) = 0$ for all $(i, j)$. By induction on $t \ge 0$, every gradient entry for $(W_1, b_1, W_2)$ vanishes identically, locking $(W_1(t), b_1(t), W_2(t)) = (W_1(0), b_1(0), W_2(0))$ ($\theta_t = \theta_0$ absent a trained readout bias) and collapsing $f_{\theta_t}(x_i) = b_2(t)$ for all $t \ge 0$. Likewise, along any constant plateau $\sigma \equiv c_0$ with zero readout bias gradient $g_{b_2} = 0$, we have $\bar{S}_{\mathrm{sym},\sigma,h} \equiv 0$ (hence $g_{W_1} = 0$ and $g_{b_1} = 0$) and $g_{W_2} = c_0 g_{b_2} = 0$, freezing all parameters $(W_1(t), b_1(t), W_2(t), b_2(t)) = \theta_0$ permanently by induction.

\medskip
\noindent\textbf{Proposition~\ref{prop:ch18-parity-saddle-paralysis}: NTK and full-batch paralysis.}
Label the four embedded $\{\pm 1\}^2$ parity points along $(c_1, c_2)$ (with $x_l^{(k)} = 0$ for $l \notin \{c_1, c_2\}$) as
\begin{align*}
  x^{(0)}|_{c_1,c_2} &= (1, 1)\;(y_0 = +1), &
  x^{(1)}|_{c_1,c_2} &= (1, -1)\;(y_1 = -1), \\
  x^{(2)}|_{c_1,c_2} &= (-1, 1)\;(y_2 = -1), &
  x^{(3)}|_{c_1,c_2} &= (-1, -1)\;(y_3 = +1).
\end{align*}
At $W_1(0) = W_\perp$ (vanishing on $\{c_1, c_2\}$) and $b_1 = z_2\mathbf{1}_m$, every neuron evaluates the constant pre-activation $(W_\perp x^{(k)})_j + z_2 = z_2$ across all $k \in \{0, 1, 2, 3\}$. Thus $\sigma$ and $\bar{S}_{\mathrm{sym},\sigma,h}$ evaluate at the constant $z_2$ independent of $k$, making $f_{\mathrm{NTK}}(x^{(k)}; \theta) = w_0 + w_1 x_{c_1}^{(k)} + w_2 x_{c_2}^{(k)}$ affine in $(x_{c_1}, x_{c_2})$ for every $(W_1, b_1', w_2, b_2)$. Since $\sum_{k=0}^3 y_k f_{\mathrm{NTK}}(x^{(k)}; \theta) = 0$ and $\log(1 + e^u) \ge \log 2 + u/2$ (from $1 + e^u - 2 e^{u/2} = (1 - e^{u/2})^2 \ge 0$), we obtain $\mathcal{L}_{\mathrm{CE}}(f_{\mathrm{NTK}}(\cdot; \theta)) \ge \log 2$ identically. For full-batch ($B = 4$) discrete-jet CE-SGD starting at $W_1(0) = W_\perp$ with any $(w_2(0), b_2(0))$, induction on $t$ shows $W_{1,:,\{c_1,c_2\}}(t) \equiv 0$: all four logits equal $f_t := b_2(t) + \sigma(z_2)\sum_{j=1}^m w_{2,j}(t)$, hence $q_0 = q_3 = (1 + e^{f_t})^{-1} =: q_+$ and $q_1 = q_2 = (1 + e^{-f_t})^{-1} =: q_-$, so for every $j \in [m]$ and $l \in \{c_1, c_2\}$,
\[
  \sum_{k=0}^3 y_k q_k\,\bar{S}_{\mathrm{sym},\sigma,h}(z_2)\,x_l^{(k)}
  \;=\;
  \bar{S}_{\mathrm{sym},\sigma,h}(z_2)\Bigl[q_+\bigl(x_l^{(0)} + x_l^{(3)}\bigr) - q_-\bigl(x_l^{(1)} + x_l^{(2)}\bigr)\Bigr]
  \;=\; 0.
\]
Hence $W_{1,:,\{c_1,c_2\}}(t) \equiv 0$ permanently, leaving $f_{\theta_t}(x^{(k)}) \equiv f_t$ constant with risk $\frac{1}{2}(\log(1 + e^{-f_t}) + \log(1 + e^{f_t})) = \log(e^{f_t/2} + e^{-f_t/2}) \ge \log 2$ for all $t \ge 0$. Whenever $f_{\theta_0} \equiv 0$, $q_0 = q_1 = q_2 = q_3 = \frac{1}{2}$ also yields $\sum_k y_k q_k = 0$ and $\sum_k y_k q_k \sigma(z_2) = 0$, giving $\nabla_\theta\mathcal{L}_{\mathrm{CE}}(\theta_0) = 0$.

\medskip
\noindent\textbf{Theorem~\ref{thm:init-necessity-sufficiency}: Unplanted proper mini-batch \textup{($B = 3 < 4$)} breakout.}
Under i.i.d.\ Rademacher $w_2(0) \in \{\pm\delta_0\}^m$, the complementary monochromatic events $\{G_s = \emptyset\}$ and $\{G_{-s} = \emptyset\}$ are disjoint and each has probability $2^{-m}$, so $\mathbb{P}[m_s \ge 1 \wedge m_{-s} \ge 1] = 1 - 2^{1-m}$. Fix any realization with $m_s, m_{-s} \ge 1$ ($m_s + m_{-s} = m$). Write $q(u) := (1 + e^u)^{-1}$ and $\ell(u) := \log(1 + e^{-u})$. Under the baseline-centered gauge~\textup{(\textbf{H-DC1})}, replace $\sigma$ by the centered activation $\tilde{\sigma}(z) := \sigma(z) - \sigma(z_2)$ (absorbing the constant anchor offset into the trained readout bias $b_2$), which preserves monotonicity, $L_\sigma$-Lipschitzness, every forward difference $\Delta_h^{(k)}\tilde{\sigma} = \Delta_h^{(k)}\sigma$, and every symmetric secant $\bar{S}_{\mathrm{sym},\tilde{\sigma},h} = \bar{S}_{\mathrm{sym},\sigma,h}$. Thus $\tilde{\sigma}(z_2) = 0$ holds identically for \emph{both} $\mathrm{ReLU}$ at $z_2 = 0$ (where $\sigma(0) = 0$ directly and the step-$1$ symmetric secant $\bar{S}_{\mathrm{sym},\mathrm{ReLU},h}(0) = \frac{1}{2}$ probes $\pm h$ across the kink) and shifted-anchor $\tanh \in \JMk{2}$ at $z_2 = \pm h$ (where $\tilde{\sigma}(z_2) = 0$ and both the smooth pointwise slope and the symmetric secant fire in the same positive sign). For brevity we drop the tilde and write $\sigma$ for $\tilde{\sigma}$ (so $\sigma(z_2) = 0$) throughout Steps~1--3.

\smallskip
\emph{Step 1 (Exact two-group diagonal symmetry in Phase~1, $0 \le t \le T_1$).}
We verify by induction over all Phase~1 steps $0 \le t \le T_1$ under $\mathcal{B}_1 = \{0, 1, 2\}$ (never invoked in Phase~2, where general $\mathcal{B}^{(r)}$ break diagonal symmetry) that
\begin{align*}
  W_{1,j,l}(t) &= W_{\perp,j,l}\quad (l \notin \{c_1, c_2\}), \\
  \bigl(W_{1,j,c_1}(t), W_{1,j,c_2}(t)\bigr) &= \begin{cases}
    s\,u_+(t)\,(1, 1), & j \in G_s, \\
    -s\,u_-(t)\,(1, 1), & j \in G_{-s},
  \end{cases}
  \qquad
  w_{2,j}(t) = \begin{cases}
    s\,v_+(t), & j \in G_s, \\
    s\,v_-(t), & j \in G_{-s},
  \end{cases}
\end{align*}
with initial state $u_+(0) = u_-(0) = 0$, $v_+(0) = +\delta_0$, $v_-(0) = -\delta_0$, $b_2(0) = 0$. The base case $t = 0$ holds by definition. Given the ansatz at $t$:
\begin{itemize}[leftmargin=1.4em,itemsep=1pt]
  \item For $l \notin \{c_1, c_2\}$, $x_l^{(k)} = 0$ for all $k$, so $W_{1,j,l}(t+1) = W_{1,j,l}(t) = W_{\perp,j,l}$.
  \item Pre-activations depend only on the group: $z_+(x^{(0)}) = z_2 + 2su_+$, $z_+(x^{(1)}) = z_+(x^{(2)}) = z_2$, $z_+(x^{(3)}) = z_2 - 2su_+$, and $z_-(x^{(0)}) = z_2 - 2su_-$, $z_-(x^{(1)}) = z_-(x^{(2)}) = z_2$, $z_-(x^{(3)}) = z_2 + 2su_-$.
  \item Hence $f_{\theta_t}(x^{(1)}) = f_{\theta_t}(x^{(2)}) = b_2(t)$ (using $\sigma(z_2) = 0$) and $q_1(t) = q_2(t) = q(-b_2(t))$ identically.
  \item On the Phase~1 batch $\mathcal{B}_1 = \{0, 1, 2\}$, the contributions of $k = 1$ and $k = 2$ to the $(c_1, c_2)$ weight update equal $-q_1(t)\bar{S}_{\mathrm{sym},\sigma,h}(z_2)[(1,-1) + (-1,1)] = (0, 0)$ identically. The remaining points $x^{(0)} = (1,1)$ and $x^{(3)} = (-1,-1)$ both lie on $\operatorname{span}\{(1,1)\}$, and all units within $G_s$ (resp.\ $G_{-s}$) share identical $(W_{1,j,(c_1,c_2)}, w_{2,j})$, preserving the ansatz identically at $t + 1$.
\end{itemize}
Notice $|W_{1,j,c_1}(t) + W_{1,j,c_2}(t)|$ equals $|2u_+(t)|$ on $G_s$ and $|2u_-(t)|$ on $G_{-s}$.

\smallskip
\emph{Step 2 (Phase~1: $\mathcal{B}_1 = \{0, 1, 2\}$, immediate escape, self-regulated $b_2$, and finite hitting time $T_1$).}
Fix the explicit calibration constants
\begin{align*}
  V_{\mathrm{slope}} &:= \frac{L_\sigma h}{2\delta_0 w_{\min}}, &
  V_{\mathrm{cap}} &:= \delta_0 + V_{\mathrm{slope}}\frac{h}{2}, &
  F_{\max} &:= m V_{\mathrm{cap}} L_\sigma h, \\
  B_\Psi^2 &:= m L_\sigma^2\Bigl(\frac{9}{8}h\Bigr)^2 + 1, &
  \eta_{\max} &:= \min\Bigl(1,\; \frac{3 r_{\mathrm{act}}}{4 V_{\mathrm{cap}} L_\sigma},\; \frac{1}{8 B_\Psi^2}\Bigr).
\end{align*}
On $\mathcal{B}_1 = \{0, 1, 2\}$ ($y_0 = +1, y_1 = y_2 = -1$) at uniform rate $\eta \in (0, \eta_{\max}]$, using $s^2 = 1$ and $\sigma(z_2) = 0$, the reduced state evolves by
\begin{align*}
  u_+(t+1) &= u_+(t) + \tfrac{\eta}{3}\,q_0(t)\,v_+(t)\,\bar{S}_{\mathrm{sym},\sigma,h}(z_2 + 2 s u_+(t)), \\
  u_-(t+1) &= u_-(t) + \tfrac{\eta}{3}\,q_0(t)\,(-v_-(t))\,\bar{S}_{\mathrm{sym},\sigma,h}(z_2 - 2 s u_-(t)), \\
  v_+(t+1) &= v_+(t) + \tfrac{\eta}{3}\,q_0(t)\,s\sigma(z_2 + 2 s u_+(t)), \\
  (-v_-(t+1)) &= (-v_-(t)) + \tfrac{\eta}{3}\,q_0(t)\,\bigl(-s\sigma(z_2 - 2 s u_-(t))\bigr), \\
  b_2(t+1) &= b_2(t) + \tfrac{\eta}{3}\bigl(q_0(t) - 2 q_1(t)\bigr),
\end{align*}
where $q_0(t) = q(b_2(t) + F_0(t))$, $q_1(t) = q(-b_2(t))$, and $F_0(t) := m_s v_+(t) s\sigma(z_2 + 2su_+(t)) + m_{-s}(-v_-(t))(-s\sigma(z_2 - 2su_-(t)))$. In particular, at $t = 0$: $q_0(0) = q_1(0) = \frac{1}{2}$, so
\[
  u_+(1) \;=\; u_-(1) \;=\; \frac{\eta}{6}\,\delta_0\,\bar{S}_{\mathrm{sym},\sigma,h}(z_2) \;\ge\; \frac{2}{3}\eta q_0(0)\delta_0 w_{\min} \;=\; \frac{\eta}{3}\,\delta_0 w_{\min} \;>\; 0,
\]
immediately escaping the $W_1(0) = W_\perp$ saddle at step~$1$ for every $\sigma \in \JMk{k_*}$ (even before any Phase-2 condition is checked).

We maintain by induction the Phase-1 invariant (for every $t$ such that $\max(2u_+(r), 2u_-(r)) < h - r_{\mathrm{act}}/2$ for all $r < t$):
\[
  0 \le 2u_\pm(t) \le h, \quad
  \delta_0 \le v_+(t),\; -v_-(t) \le \delta_0 + V_{\mathrm{slope}} u_+(t), \quad
  b_2(t) \in \bigl[-F_{\max} - \log 2 - \tfrac{2\eta}{3},\; \tfrac{\eta}{3}\bigr].
\]
The base case $t = 0$ is immediate. Assuming the invariant at $t$ with $\max(2u_+(t), 2u_-(t)) < h - r_{\mathrm{act}}/2$:
\begin{enumerate}[label=\textup{(\roman*)},leftmargin=2em,itemsep=1pt]
  \item By monotonicity of $\sigma \in \JMk{k_*}^{\mathrm{qm}}(0)$ (Theorem~\ref{thm:init-necessity-sufficiency}) and $\sigma(z_2) = 0$, both $s\sigma(z_2 + 2su_+(t)) \ge 0$ and $-s\sigma(z_2 - 2su_-(t)) \ge 0$, and $L_\sigma$-Lipschitzness with $2u_\pm(t) \le h$ bounds both by $L_\sigma h$. Also $v_+(t), -v_-(t) \in [\delta_0, V_{\mathrm{cap}}]$ since $u_+(t) \le h/2$, giving $0 \le F_0(t) \le (m_s + m_{-s}) V_{\mathrm{cap}} L_\sigma h = F_{\max}$.
  \item \emph{Self-regulated $b_2$:} Because $q_0(t), q_1(t) \in (0, 1)$, we have $q_0(t) - 2q_1(t) \in (-2, 1)$. If $b_2(t) \ge 0$, then $b_2(t) + F_0(t) \ge 0$ gives $q_0(t) \le \frac{1}{2}$ and $q_1(t) \ge \frac{1}{2}$, so $q_0(t) - 2q_1(t) \le -\frac{1}{2} < 0$ and $b_2(t+1) < b_2(t) \le \eta/3$; if $b_2(t) < 0$, then $b_2(t+1) < \eta/3$. If $b_2(t) \le -F_{\max} - \log 2$, then $b_2(t) + F_0(t) \le -\log 2$ gives $q_0(t) \ge \frac{2}{3}$ and $b_2(t) \le -\log 2$ gives $q_1(t) \le \frac{1}{3}$, so $q_0(t) - 2q_1(t) \ge 0$ and $b_2(t+1) \ge b_2(t) \ge -F_{\max} - \log 2 - 2\eta/3$; if $b_2(t) > -F_{\max} - \log 2$, then $b_2(t+1) > -F_{\max} - \log 2 - 2\eta/3$. Thus $b_2(t+1) \in [-F_{\max} - \log 2 - 2\eta/3, \eta/3]$.
  \item \emph{Secant floor and $v_\pm$ slope control:} Since $0 \le 2u_+(t) \le h$, $\bar{S}_{\mathrm{sym},\sigma,h}(z_2 + 2su_+(t)) \ge 2w_{\min}$. Hence $\Delta u_+(t) := u_+(t+1) - u_+(t) \ge \frac{2}{3}\eta q_0(t)\delta_0 w_{\min}$, while $0 \le v_+(t+1) - v_+(t) \le \frac{\eta}{3} q_0(t) L_\sigma h = V_{\mathrm{slope}}\cdot\frac{2}{3}\eta q_0(t)\delta_0 w_{\min} \le V_{\mathrm{slope}}\Delta u_+(t)$, and identically $0 \le (-v_-(t+1)) - (-v_-(t)) \le V_{\mathrm{slope}}\Delta u_+(t)$. This preserves $\delta_0 \le v_+(t+1), -v_-(t+1) \le \delta_0 + V_{\mathrm{slope}} u_+(t+1)$.
  \item \emph{Overshoot control:} Since $q_0(t) \le 1$, $v_+(t), -v_-(t) \le V_{\mathrm{cap}}$, and $\bar{S}_{\mathrm{sym},\sigma,h} \in [0, L_\sigma]$, we have $0 \le 2u_\pm(t+1) - 2u_\pm(t) \le \frac{2}{3}\eta V_{\mathrm{cap}} L_\sigma \le r_{\mathrm{act}}/2$ (by $\eta \le \frac{3 r_{\mathrm{act}}}{4 V_{\mathrm{cap}} L_\sigma}$). Together with $2u_\pm(t) < h - r_{\mathrm{act}}/2$, this yields $0 \le 2u_\pm(t+1) \le h$.
\end{enumerate}
Finally, $b_2(t) + F_0(t) \le F_{\max} + \eta/3 \le F_{\max} + \frac{1}{3}$ (since $\eta \le 1$), so $q_0(t) \ge q_{\min} := (1 + e^{F_{\max} + 1/3})^{-1} > 0$, whence $2u_+(t+1) - 2u_+(t) \ge \frac{4}{3}\eta q_{\min}\delta_0 w_{\min} > 0$. Since $2u_+(t) < h$ throughout Phase~1, Phase~1 must terminate at some finite $T_1 \ge 1$ with $T_1 \le \lceil 3h/(4\eta q_{\min}\delta_0 w_{\min})\rceil$, $\max(2u_+(T_1), 2u_-(T_1)) \in [h - r_{\mathrm{act}}/2, h]$, and $2u_\pm(T_1) \in [0, h]$. Since $r_{\mathrm{act}} \le h/4$ and the maximizing group has size $\ge 1$,
\[
  \|W_1(T_1) - W_1(0)\|_F^2
  \;\ge\;
  2\Bigl(\frac{h - r_{\mathrm{act}}/2}{2}\Bigr)^2
  \;=\;
  \frac{(h - r_{\mathrm{act}}/2)^2}{2}
  \;\ge\;
  \frac{49}{128}\,h^2
  \;>\;
  \frac{1}{4}\,h^2,
\]
giving $\|W_1(T_1) - W_1(0)\|_F \ge \frac{7}{8\sqrt{2}}h > h/2$.

\smallskip
\emph{Step 3 (Phase~2: pure proper $B = 3$ cyclic mini-batches, zero $B = 4$ switch, convex Lyapunov arrival).}
Write $\theta_{\mathrm{out}}(t) := (w_2(t), b_2(t)) \in \mathbb{R}^{m+1}$ and $\Psi_k(t) := (\sigma(z_1(x^{(k)}; t)), \allowbreak\dots, \allowbreak\sigma(z_m(x^{(k)}; t)), \allowbreak 1) \in \mathbb{R}^{m+1}$, so $f_{\theta_t}(x^{(k)}) = \langle\theta_{\mathrm{out}}(t), \Psi_k(t)\rangle$. In Phase~2 ($t \ge T_1$), continue with \emph{pure} proper $3$-point mini-batches cycling deterministically across $\mathcal{B}^{(r)} := \{0, 1, 2, 3\} \setminus \{r\}$: set $\mathcal{B}_t := \allowbreak \mathcal{B}^{((t - T_1) \bmod 4)}$, $\mathcal{L}_{\mathcal{B}, t}(\theta_{\mathrm{out}}) := \allowbreak \frac{1}{3}\sum_{k \in \mathcal{B}} \ell(y_k\langle\theta_{\mathrm{out}}, \Psi_k(t)\rangle)$, and $g_{\mathcal{B}, t} := \allowbreak \nabla_{\theta_{\mathrm{out}}}\mathcal{L}_{\mathcal{B}, t}(\theta_{\mathrm{out}}(t)) = \allowbreak -\frac{1}{3}\sum_{k \in \mathcal{B}} y_k q_k(t)\Psi_k(t)$, so $\theta_{\mathrm{out}}(t+1) = \theta_{\mathrm{out}}(t) - \eta g_{\mathcal{B}_t, t}$ (zero $B = 4$ full-batch switch). Note that $q(u)^2 \le q(u) \le \ell(u)$ holds globally for every $u \in \mathbb{R}$, since $q(u) = 1 - p(u) \le -\log p(u) = \ell(u)$ (from $e^{-z} \ge 1 - z$ at $z = -\log p(u)$) and $q(u) \in (0, 1)$.

Whenever the per-neuron $\ell_1$ hidden-weight drift obeys $\|W_{1,j,(c_1,c_2)}(t) - W_{1,j,(c_1,c_2)}(T_1)\|_1 \le \rho_2 \le h/8$ for all $j \in [m]$ (without assuming Phase~1's diagonal symmetry in Phase~2), H\"older's inequality over $x^{(k)}|_{c_1,c_2} \in \{\pm 1\}^2$ gives
\[
  \bigl|z_j(x^{(k)}; t) - z_j(x^{(k)}; T_1)\bigr|
  \;\le\; \bigl\|W_{1,j,(c_1,c_2)}(t) - W_{1,j,(c_1,c_2)}(T_1)\bigr\|_1
  \;\le\; \rho_2 \;\le\; \tfrac{h}{8}
\]
for every $j \in [m]$ and every corner $k \in \{0, 1, 2, 3\}$. Since $|z_j(x^{(k)}; T_1) - z_2| \le h$ from Phase~1, this implies $|z_j(x^{(k)}; t) - z_2| \le \frac{9}{8}h$, hence $|\sigma(z_j(x^{(k)}; t))| \le L_\sigma(\frac{9}{8}h)$ (using $\sigma(z_2) = 0$) and $\|\Psi_k(t)\|_2^2 \le m L_\sigma^2(\frac{9}{8}h)^2 + 1 =: B_\Psi^2$. By Jensen's inequality and $q_k^2 \le q_k \le \ell(u_k)$, every $3$-point batch $\mathcal{B} \in \binom{[4]}{3}$ satisfies
\[
  \|g_{\mathcal{B}, t}\|_2^2
  \;\le\; B_\Psi^2 \cdot \frac{1}{3}\sum_{k \in \mathcal{B}} q_k(t)^2
  \;\le\; B_\Psi^2\,\mathcal{L}_{\mathcal{B}, t}(\theta_{\mathrm{out}}(t)).
\]
Therefore, for any target readout $\theta_{\mathrm{out}}^* \in \mathbb{R}^{m+1}$ and any $\eta \in (0, 1/B_\Psi^2]$, convexity of $\mathcal{L}_{\mathcal{B}_t, t}$ yields pathwise
\begin{equation}
\begin{split}
  \|\theta_{\mathrm{out}}(t + 1) - \theta_{\mathrm{out}}^*\|_2^2
  &\;\le\; \|\theta_{\mathrm{out}}(t) - \theta_{\mathrm{out}}^*\|_2^2
           - 2\eta\bigl(\mathcal{L}_{\mathcal{B}_t, t}(\theta_{\mathrm{out}}(t)) - \mathcal{L}_{\mathcal{B}_t, t}(\theta_{\mathrm{out}}^*)\bigr)
           + \eta^2 B_\Psi^2\,\mathcal{L}_{\mathcal{B}_t, t}(\theta_{\mathrm{out}}(t)) \\
  &\;\le\; \|\theta_{\mathrm{out}}(t) - \theta_{\mathrm{out}}^*\|_2^2
           - \eta(2 - \eta B_\Psi^2)\,\mathcal{L}_{\mathcal{B}_t, t}(\theta_{\mathrm{out}}(t))
           + 2\eta\,\mathcal{L}_{\mathcal{B}_t, t}(\theta_{\mathrm{out}}^*).
\end{split}
\label{eq:xor-readout-lyap}
\end{equation}
To bound the per-step $\ell_1$ hidden-weight drift across \emph{all} four proper $3$-point batches $\mathcal{B}^{(r)}$ ($r \in \{0, 1, 2, 3\}$) with zero diagonal-symmetry assumption, write $\tilde{w}_k := q_k(t)\,\bar{S}_{\mathrm{sym},\sigma,h}(z_j(x^{(k)}; t)) \in [0, L_\sigma]$ (by monotonicity $\sigma \in \JMk{k_*}^{\mathrm{qm}}(0)$ and $L_\sigma$-Lipschitzness) and set $\tilde{w}_r := 0$ for the omitted corner $r$. Then $\sum_{k \in \mathcal{B}^{(r)}} y_k \tilde{w}_k x^{(k)}|_{c_1,c_2} = (A + B,\, A - B)$ with $A := \tilde{w}_0 - \tilde{w}_3 \in [-L_\sigma, L_\sigma]$ and $B := \tilde{w}_2 - \tilde{w}_1 \in [-L_\sigma, L_\sigma]$ (e.g.\ on $\mathcal{B}^{(1)}$, $|(\tilde{w}_0 - \tilde{w}_3) + \tilde{w}_2| + |(\tilde{w}_0 - \tilde{w}_3) - \tilde{w}_2| = 2\max(|\tilde{w}_0 - \tilde{w}_3|, \tilde{w}_2) \le 2 L_\sigma$). In general, $|A + B| + |A - B| = 2\max(|A|, |B|) \le 2 L_\sigma$ across all four $\mathcal{B}^{(r)}$; multiplying by $\frac{1}{3} c_{\mathrm{lr}}\eta |w_{2,j}(t)|$ yields
\[
  \bigl\|\Delta W_{1,j,(c_1,c_2)}(t)\bigr\|_1
  \;\le\; \tfrac{2}{3}\,c_{\mathrm{lr}}\,\eta\,|w_{2,j}(t)|\,L_\sigma
  \;\le\; \tfrac{2}{3}\,c_{\mathrm{lr}}\,\eta\,V_{\max}\,L_\sigma
\]
whenever $\|w_2(t)\|_2 \le V_{\max}$ (while $1$-step readout shift satisfies $\|\theta_{\mathrm{out}}(t + 1) - \theta_{\mathrm{out}}(t)\|_2 \le \eta B_\Psi$ and orthogonal weights $W_{1,j,l}(t) = W_{\perp,j,l}$ for $l \notin \{c_1, c_2\}$ stay permanently frozen).

\emph{Case A: $D(T_1) := a_1 a_2 - \hat{b}_1 b_2' \neq 0$.}
By monotonicity of the baseline-centered activation $\tilde{\sigma}(z) := \sigma(z) - \sigma(z_2)$ (written $\sigma$, with $\sigma(z_2) = 0$) for $\sigma \in \JMk{k_*}^{\mathrm{qm}}(0)$ (Theorem~\ref{thm:init-necessity-sufficiency}), all four evaluations $a_1, \hat{b}_1, a_2, b_2'$ are nonnegative, and $D(T_1) \neq 0$ implies $a_1 + \hat{b}_1 > 0$ and $a_2 + b_2' > 0$. Moreover, $D(T_1) > 0$ holds unconditionally for both canonical activation classes (even when $u_+(T_1) \neq u_-(T_1)$), using Phase-1 monotonicity $0 < 2u_\pm(1) \le 2u_\pm(T_1) \le h$:
\begin{enumerate}[label=\textup{(\roman*)},leftmargin=1.8em,itemsep=1pt,topsep=2pt]
  \item \emph{Strictly convex ($s = +1$) or strictly concave ($s = -1$) anchors on $[z_2 - h, z_2 + h]$} (in particular $\tanh$ at its pigeonhole anchor $z_2 = -h$ [$s = +1$] or $z_2 = +h$ [$s = -1$]): set $f(t) := s\sigma(z_2 + st)$ on $[-h, h]$. Then $f$ is nondecreasing, strictly convex on $[-h, h]$, and satisfies $f(0) = s\sigma(z_2) = 0$. For every $t \in (0, h]$, strict convexity at $0 = \frac{1}{2}t + \frac{1}{2}(-t)$ yields $0 = f(0) < \frac{1}{2}f(t) + \frac{1}{2}f(-t)$ (i.e.\ $f(t) > -f(-t)$), while strict convexity at $-t/2 = \frac{1}{2}(-t) + \frac{1}{2}0$ with monotonicity $f(-t) \le f(-t/2)$ yields $f(-t) < f(0) = 0$ (i.e.\ $-f(-t) > 0$). Evaluating at $t = 2u_\pm(T_1) \in (0, h]$ gives $a_1 > \hat{b}_1 > 0$ and $a_2 > b_2' > 0$, whence $D(T_1) = a_1 a_2 - \hat{b}_1 b_2' > 0$ unconditionally.
  \item \emph{Non-delayed flat-left-tail activations} ($\sigma(z_2 + st) = 0$ on $t \in [-h, 0]$ and $s\sigma(z_2 + st) > 0$ on $t \in (0, h]$, in particular $\mathrm{ReLU}$ at $z_2 = 0$ [$s = +1$]): since $-2u_\pm(T_1) \in [-h, 0]$, we have $\hat{b}_1 = b_2' = 0$ identically, while monotonicity with $0 < 2u_\pm(1) \le 2u_\pm(T_1) \le h$ yields $a_1 \ge s\sigma(z_2 + 2su_+(1)) > 0$ and $a_2 \ge s\sigma(z_2 + 2su_-(1)) > 0$; hence $D(T_1) = a_1 a_2 \ge s\sigma(z_2 + 2su_+(1))\cdot s\sigma(z_2 + 2su_-(1)) > 0$ unconditionally (for $\mathrm{ReLU}$ at $z_2 = 0$, $D(T_1) = \sigma(2u_+(T_1))\sigma(2u_-(T_1)) \ge \sigma(2u_+(1))\sigma(2u_-(1)) > 0$).
\end{enumerate}
(Likewise, for general $\sigma \in \JMk{k_*}^{\mathrm{qm}}(0)$ whenever both $2u_\pm(T_1) \in [h - r_{\mathrm{act}}/2, h]$, we have $|2u_\pm(T_1) - h| \le r_{\mathrm{act}}/2 = \kappa_2/(16 L_\sigma)$, so $a_1 - \hat{b}_1 = s\Delta_{2u_+(T_1)}^{(2)}\sigma(z_2 - 2u_+(T_1)) \ge \kappa_2 - 2 L_\sigma(r_{\mathrm{act}}/2) = \frac{7}{8}\kappa_2 > \frac{1}{2}\kappa_2$ and likewise $a_2 - b_2' > \frac{1}{2}\kappa_2$, yielding $D(T_1) = (a_1 - \hat{b}_1)(a_2 - b_2') + \hat{b}_1(a_2 - b_2') + b_2'(a_1 - \hat{b}_1) \ge \kappa_2^2/4 > 0$ unconditionally.) Given any $\varepsilon_{\mathrm{goal}} \in (0, \log 2)$, set
\[
  M^* := 2\log\frac{8}{\varepsilon_{\mathrm{goal}}} > 0, \qquad
  \alpha^* := \frac{2 M^*(a_2 + b_2')}{D(T_1)}, \qquad
  \beta^* := \frac{2 M^*(a_1 + \hat{b}_1)}{D(T_1)}
\]
(both sharing the sign of $D(T_1)$, so $|\alpha^*| + |\beta^*| = 2 M^*(a_1 + \hat{b}_1 + a_2 + b_2')/|D(T_1)|$), and define $\theta_{\mathrm{out}}^* = (w_2^*, b_2^*)$ by $w_{2,j}^* := s\alpha^*/m_s$ ($j \in G_s$), $w_{2,j}^* := s\beta^*/m_{-s}$ ($j \in G_{-s}$), and $b_2^* := -M^*$. At $t = T_1$, direct substitution gives exact uniform margins $y_k f^*(x^{(k)}; T_1) = M^*$ across all four corners $k \in \{0, 1, 2, 3\}$ regardless of the sign of $D(T_1)$. Set
\begin{gather*}
  \rho_2 := \min\!\Bigl(\frac{|D(T_1)|}{4 L_\sigma (a_1 + \hat{b}_1 + a_2 + b_2')},\; \frac{h}{8}\Bigr) > 0, \\
  R_{\mathrm{out}} := \|\theta_{\mathrm{out}}(T_1) - \theta_{\mathrm{out}}^*\|_2, \qquad
  V_{\max} := \|\theta_{\mathrm{out}}^*\|_2 + \sqrt{R_{\mathrm{out}}^2 + 1},
\end{gather*}
and fix the Phase-2 hidden-to-readout ratio (with $+4$ margin in the denominator) and $\varepsilon_{\mathrm{goal}}$-free step cap
\begin{align*}
  c_{\mathrm{lr}} &\;:=\; \min\!\Biggl(
    \frac{\rho_2}{\tfrac{2}{3}\,V_{\max} L_\sigma
      \bigl(\frac{2 R_{\mathrm{out}}^2}{\varepsilon_{\mathrm{goal}}} + 4\bigr)},\;\;
    \frac{B_\Psi^2}{2 V_{\max}^2 L_\sigma^2}\Biggr) \;>\; 0, \\
  0 &\;<\; \eta \;\le\; \min\!\Bigl(1,\;\; \frac{1}{8 B_\Psi^2}\Bigr).
\end{align*}
(Here $\eta$ is $\varepsilon_{\mathrm{goal}}$-free, while $c_{\mathrm{lr}}$ scales as $\Theta\bigl(\varepsilon_{\mathrm{goal}}/\log^3(1/\varepsilon_{\mathrm{goal}})\bigr)$ because $M^* = 2\log(8/\varepsilon_{\mathrm{goal}})$, $R_{\mathrm{out}}^2 = \Theta((M^*)^2)$, and $V_{\max} = \Theta(M^*)$.)
Whenever $\|W_{1,j,(c_1,c_2)}(t) - W_{1,j,(c_1,c_2)}(T_1)\|_1 \le \rho_2$ for all $j \in [m]$, each neuron pre-activation shifts by at most $\rho_2$, so $L_\sigma$-Lipschitzness perturbs each group-averaged evaluation by at most $L_\sigma\rho_2$, yielding $y_k\langle\theta_{\mathrm{out}}^*, \Psi_k(t)\rangle \ge M^* - (|\alpha^*| + |\beta^*|)L_\sigma\rho_2 \ge M^*/2 = \log(8/\varepsilon_{\mathrm{goal}})$ for all $k \in \{0, 1, 2, 3\}$. Thus \emph{every} $3$-point batch $\mathcal{B} \in \binom{[4]}{3}$ satisfies $\mathcal{L}_{\mathcal{B}, t}(\theta_{\mathrm{out}}^*) \le \exp(-M^*/2) = \varepsilon_{\mathrm{goal}}/8$, and~\eqref{eq:xor-readout-lyap} gives
\[
  \|\theta_{\mathrm{out}}(t + 1) - \theta_{\mathrm{out}}^*\|_2^2
  \;\le\; \|\theta_{\mathrm{out}}(t) - \theta_{\mathrm{out}}^*\|_2^2
           - \eta(2 - \eta B_\Psi^2)\,\mathcal{L}_{\mathcal{B}_t, t}(\theta_{\mathrm{out}}(t))
           + \tfrac{1}{4}\eta\varepsilon_{\mathrm{goal}}.
\]
Note the derivative-free $1$-line Bernoulli shift inequality for $\ell(u) = \log(1 + e^{-u})$: setting $v := u + \Delta u$ and $\Delta := |\Delta u| \ge 0$, Bernoulli's inequality $(1 + x)^r \ge 1 + r x$ ($r = e^\Delta \ge 1$, $x = e^{-v} > 0$) yields $(1 + e^{-v})^{e^\Delta} \ge 1 + e^{-(v - \Delta)} \ge 1 + e^{-u}$, and taking logarithms gives $\ell(u) \le e^{|\Delta u|}\ell(u + \Delta u)$ identically.

Write $d_t^2 := \|\theta_{\mathrm{out}}(t) - \theta_{\mathrm{out}}^*\|_2^2$ and induct over cycles $q = 0, 1, \dots$ starting at $t_q := T_1 + 4q$ while $\mathcal{L}_{\mathrm{CE}}(\theta_{t_r}) > \varepsilon_{\mathrm{goal}}$ for all $0 \le r \le q$ (so $d_{t_q}^2 \le R_{\mathrm{out}}^2 - 2 q\eta\varepsilon_{\mathrm{goal}}$, forcing $q \le M := \lfloor R_{\mathrm{out}}^2/(2\eta\varepsilon_{\mathrm{goal}})\rfloor$, and $\|W_{1,j,(c_1,c_2)}(t_q) - W_{1,j,(c_1,c_2)}(T_1)\|_1 \le 4q\cdot\frac{2}{3} c_{\mathrm{lr}}\eta V_{\max} L_\sigma$). For every intermediate offset $j \in \{0, 1, 2, 3\}$, adding at most $\frac{1}{4}\eta\varepsilon_{\mathrm{goal}}$ (hence $\le \frac{1}{2}\eta\varepsilon_{\mathrm{goal}}$) per step gives
\[
  d_{t_q + j}^2
  \;\le\; R_{\mathrm{out}}^2 + \tfrac{3}{2}\eta\varepsilon_{\mathrm{goal}}
  \;<\; R_{\mathrm{out}}^2 + 1
\]
(as $\eta \le \frac{1}{8 B_\Psi^2} \le \frac{1}{8}$ and $\varepsilon_{\mathrm{goal}} < \log 2 < 1$), so $\|w_2(t_q + j)\|_2 \le \|\theta_{\mathrm{out}}(t_q + j)\|_2 \le V_{\max}$ and $\|W_{1,j',(c_1,c_2)}(t_q + j) - W_{1,j',(c_1,c_2)}(T_1)\|_1 \le (4q + j)\frac{2}{3} c_{\mathrm{lr}}\eta V_{\max} L_\sigma \le (\frac{2 R_{\mathrm{out}}^2}{\varepsilon_{\mathrm{goal}}} + 4)\frac{2}{3} c_{\mathrm{lr}} V_{\max} L_\sigma \le \rho_2$ inductively across all $j \in \{0, 1, 2, 3\}$ and through $t_{q+1}$. Across $j \le 3$ steps inside cycle $q$, each corner margin changes by at most
\[
  \bigl|y_k f_{\theta_{t_q+j}}(x^{(k)}) - y_k f_{\theta_{t_q}}(x^{(k)})\bigr|
  \;\le\; 3\eta B_\Psi^2 + 3\cdot\tfrac{2}{3}\,c_{\mathrm{lr}}\eta V_{\max}^2 L_\sigma^2
  \;\le\; 3\eta B_\Psi^2 + 2 c_{\mathrm{lr}}\eta V_{\max}^2 L_\sigma^2
  \;\le\; 4\eta B_\Psi^2.
\]
Setting $L_j := \mathcal{L}_{\mathcal{B}^{(j)}, t_q+j}(\theta_{\mathrm{out}}(t_q + j))$, the Bernoulli inequality gives $\mathcal{L}_{\mathcal{B}^{(j)}, t_q}(\theta_{\mathrm{out}}(t_q)) \le e^{4\eta B_\Psi^2} L_j$. Since $\eta \le \frac{1}{8 B_\Psi^2}$ implies $4\eta B_\Psi^2 \le \frac{1}{2}$, $e^{1/2} < \frac{7}{4}$ (as $e < 3 < \frac{49}{16}$), and $\frac{7}{4} < \frac{15}{8} \le 2 - \eta B_\Psi^2$, summing over $j = 0, 1, 2, 3$ yields
\[
  4\,\mathcal{L}_{\mathrm{CE}}(\theta_{t_q})
  \;=\; \sum_{j=0}^3 \mathcal{L}_{\mathcal{B}^{(j)}, t_q}(\theta_{\mathrm{out}}(t_q))
  \;\le\; e^{4\eta B_\Psi^2}\sum_{j=0}^3 L_j
  \;\le\; \tfrac{7}{4}\sum_{j=0}^3 L_j
  \;\le\; (2 - \eta B_\Psi^2)\sum_{j=0}^3 L_j.
\]
Summing the one-step Lyapunov bound over $j = 0, 1, 2, 3$ therefore delivers the net $4$-step drop
\[
  d_{t_{q+1}}^2
  \;\le\; d_{t_q}^2 - 4\eta\,\mathcal{L}_{\mathrm{CE}}(\theta_{t_q}) + \eta\varepsilon_{\mathrm{goal}}
  \;\le\; d_{t_q}^2 - 3\eta\varepsilon_{\mathrm{goal}}
  \;\le\; d_{t_q}^2 - 2\eta\varepsilon_{\mathrm{goal}}
  \;\le\; R_{\mathrm{out}}^2 - 2(q + 1)\eta\varepsilon_{\mathrm{goal}}.
\]
If $\mathcal{L}_{\mathrm{CE}}(\theta_{t_q}) > \varepsilon_{\mathrm{goal}}$ persisted through $q = M := \lfloor R_{\mathrm{out}}^2/(2\eta\varepsilon_{\mathrm{goal}})\rfloor$, we would obtain $0 \le d_{t_{M+1}}^2 \le R_{\mathrm{out}}^2 - 2(M + 1)\eta\varepsilon_{\mathrm{goal}} < 0$, a contradiction. Hence there exists $\tau = t_q$ with $\mathcal{L}_{\mathrm{CE}}(\theta_\tau) \le \varepsilon_{\mathrm{goal}} < \log 2$ and
\[
  \tau - T_1 \;\le\; 4\Bigl\lfloor\frac{R_{\mathrm{out}}^2}{2\eta\varepsilon_{\mathrm{goal}}}\Bigr\rfloor
  \;\le\; 4\Bigl\lceil\frac{R_{\mathrm{out}}^2}{\eta\varepsilon_{\mathrm{goal}}}\Bigr\rceil
\]
(zero off-by-$3$ overshoot). On a neuron $j$ belonging to the group attaining $\max(2u_\pm(T_1)) \ge \frac{7}{8}h$, reverse triangle inequality in $\ell_1$ gives $\|W_{1,j,(c_1,c_2)}(\tau)\|_1 \ge \frac{7}{8}h - \rho_2 \ge \frac{3}{4}h$, and Cauchy--Schwarz on $\mathbb{R}^2$ ($\|w\|_2 \ge \|w\|_1/\sqrt{2}$) yields $\|W_1(\tau) - W_1(0)\|_F \ge \frac{3}{4\sqrt{2}}h > h/2$ with zero $B = 4$ full-batch switch. (Equivalently, under uniform without-replacement draws $\mathcal{B}_t \sim \mathrm{Unif}\binom{[4]}{3}$, $\mathbb{E}_{\mathcal{B}_t}[\mathcal{L}_{\mathcal{B}_t, t}(\theta_{\mathrm{out}}(t))] = \mathcal{L}_{\mathrm{CE}}(\theta_t)$ yields the identical expected arrival bound $\mathbb{E}[\min(\tau - T_1, K)] \le \frac{2 R_{\mathrm{out}}^2}{\eta\varepsilon_{\mathrm{goal}}}$ prior to $\ell_1$ drift exit.) \hfill$\blacksquare$

\paragraph{Proof of Lemmas~\ref{lem:ch16-valley-test-ceiling}--\ref{lem:ch16-macro-valley-concentration}, Theorem~\ref{thm:ch10-unseen-test-generalization}, Theorem~\ref{thm:ch18-dlap-coherence-law}, and Proposition~\ref{prop:ch10-memorization-nontransfer}.}
In Lemma~\ref{lem:ch16-valley-test-ceiling}: centering $\bar{z}_c = z_c - \frac{1}{C}\sum_k z_k$ preserves $\bar{z}_y - \bar{z}_c = z_y - z_c$ and contracts $\|\bar{z}\|_2^2 = \|z\|_2^2 - \frac{1}{C}(\sum_k z_k)^2 \le \|z\|_2^2$. For~\textup{(1)}, $((z'_c-z_c)-(z'_y-z_y))^2 \le 2((z'_y-z_y)^2 + (z'_c-z_c)^2) \le 2\|z'-z\|_2^2$ gives $\frac{1}{2}(\gamma_{\mathrm{tr}}-\gamma_{\mathrm{test}})^2\mathbf{1}\{\gamma_{\mathrm{margin}}(\bar{f}(x'), y) \le \gamma_{\mathrm{test}}\} \le \|\bar{f}(x') - \bar{f}_{\mathrm{tr}}\|_2^2$ ($\gamma_{\mathrm{margin}}(\bar{f}_{\mathrm{tr}}, y) \ge \gamma_{\mathrm{tr}} > \gamma_{\mathrm{test}}$); for~\textup{(2)}, writing $\bar{f}(x') - \bar{f}_{\mathrm{tr}} = \int_X \alpha_{x'}(x)((\bar{f}(x') - \bar{f}(x)) + (\bar{f}(x) - \bar{f}_{\mathrm{tr}}))\,\mathrm{d}\mu(x)$ with $\alpha_{x'}(x) := K(x,x')/d(x')$ ($d(x') := \int_X K(x,x')\,\mathrm{d}\mu(x) \ge \kappa_{\mathrm{cov}} > 0$, $\int_X\alpha_{x'}(x)\,\mathrm{d}\mu(x) = 1$), Jensen's inequality, Tonelli's theorem, and $(a+b)^2 \le 2a^2+2b^2$ give $\int_X\|\bar{f}(x') - \bar{f}_{\mathrm{tr}}\|_2^2\,\mathrm{d}\nu(x') \le \frac{2}{\kappa_{\mathrm{cov}}}\mathcal{E}_{\mu,\nu}(\bar{f}) + \frac{2\nu(X) K_{\max}}{\kappa_{\mathrm{cov}}\lambda_{\mathrm{tr}}}\mathcal{E}_\mu(\bar{f})$, yielding~\eqref{eq:unseen-test-risk}. In Lemma~\ref{lem:ch16-macro-valley-concentration}: for~\textup{(1)}, test independence gives $\mathbb{E}_{\omega'}[\mathcal{E}_{\mu_\omega,\nu_{\omega'}}(\mathcal{A}(\omega))] = \mathcal{E}_{\mu_\omega,\pi}(\mathcal{A}(\omega))$; for~\textup{(2)}, Chebyshev + union bound give $\mathbb{P}_\omega[\exists a, |\mu_\omega(V_a) - \pi(V_a)| > \frac{1}{2}\pi(V_a)] \le \sum_a \frac{\pi(V_a)(1-\pi(V_a))/N}{(\pi(V_a)/2)^2} = \frac{4}{N}\sum_a\frac{1-\pi(V_a)}{\pi(V_a)}$, while finite-product MGF factorization $\mathbb{E}_\omega[e^{u N\mu_\omega(V_a)}] = (1 + \pi(V_a)(e^u - 1))^N \le e^{N\pi(V_a)(e^u - 1)}$ at rational tilts $u = \frac{2}{5}$ ($e^{2/5} - \frac{8}{5} \le -\frac{1}{12}$) and $u = -\frac{2}{3}$ ($e^{-2/3} - \frac{2}{3} \le -\frac{1}{12}$) sharpens this failure bound to $\le 2\sum_a e^{-N\pi(V_a)/12}$. In Theorem~\ref{thm:ch10-unseen-test-generalization}, on this coverage event $\mathcal{E}_{\mathrm{cov}}$, macro-valley-constant $K(x, x') = K_{\mathrm{val}}(V(x), V(x'))$ and $\mu_\omega(V_a) \in [\frac{1}{2}\pi(V_a), \frac{3}{2}\pi(V_a)]$ ($\pi(V_a) \le 2\mu_\omega(V_a)$) give the deterministic operator transfers $\mathcal{E}_{\mu_\omega,\pi}(\bar{f}_V) \le 2\mathcal{E}_{\mu_\omega,\mu_\omega}(\bar{f}_V) = 4\mathcal{E}_{\mu_\omega}(\bar{f}_V)$, $\mathcal{E}_\pi(\bar{f}_V) \le 4\mathcal{E}_{\mu_\omega}(\bar{f}_V)$, $\kappa_{\mathrm{cov}}(\mu_\omega) \ge \frac{1}{2}\kappa_{\mathrm{cov},\pi}$, and---around the empirical macro-valley mean $\bar{f}_{\mathrm{mean},\mu} := \sum_a \mu_\omega(V_a)\bar{f}_V(a)$ minimizing empirical squared variance---$\sum_x \mu_\omega(x)\|\bar{f}_V(V(x)) - \bar{f}_{\mathrm{mean},\mu}\|_2^2 \le \sum_x \mu_\omega(x)\|\bar{f}_V(V(x)) - \bar{f}_{\mathrm{mean},\pi}\|_2^2 \le \frac{3}{2}\mathrm{Var}_\pi(\bar{f}_V) \le \frac{3}{2\lambda_{\mathrm{pop}}}\mathcal{E}_\pi(\bar{f}_V) \le \frac{6}{\lambda_{\mathrm{pop}}}\mathcal{E}_{\mu_\omega}(\bar{f}_V)$, certifying $\lambda_{\mathrm{tr}}(\mu_\omega) \ge \frac{1}{6}\lambda_{\mathrm{pop}}$ around $\bar{f}_{\mathrm{mean},\mu}$ (and identically around $\bar{f}_{\mathrm{mean},\pi}$); partitioning $\{x : \gamma_{\mathrm{margin}}(\bar{f}_{\theta_\tau}(x), y_{\mathrm{val}}) \le \gamma_{\mathrm{test}}\}$ by whether $\sqrt{2}\,\|\bar{f}_{\theta_\tau}(x) - \bar{f}_V(V(x))\|_2 \ge \Delta_{\mathrm{val}}$ applies~\eqref{eq:unseen-test-risk} to $\bar{f}_V$ centered at $\bar{f}_{\mathrm{mean},\mu}$ (or $\bar{f}_{\mathrm{mean},\pi}$) at reduced margin gap $\gamma_{\mathrm{tr}} - \Delta_{\mathrm{val}} - \gamma_{\mathrm{test}} > 0$ and adds Markov's intra-valley tail $\pi(\{2\|\bar{f}_{\theta_\tau} - \bar{f}_V\|_2^2 \ge \Delta_{\mathrm{val}}^2\}) \le \frac{2}{\Delta_{\mathrm{val}}^2}\mathcal{E}_{\mathrm{intra}}(\tau)$ (which drops out whenever $\sqrt{2}\,\|\bar{f}_{\theta_\tau}(x) - \bar{f}_V(V(x))\|_2 \le \Delta_{\mathrm{val}}$ pointwise), yielding~\eqref{eq:unseen-test-risk-pop}. \emph{Extension to arbitrary probability measures and Borel $\mathbb{R}^d$ (Theorem~\ref{thm:ch10-unseen-test-generalization} and Proposition~\ref{prop:ch16-effective-lipschitz-borel}):} On any measurable space $(X, \mathcal{F})$ with arbitrary probability measure $\pi$ and finite measurable macro-valley partition $V : X \to [M_{\mathrm{val}}]$ ($V^{-1}(\{a\}) \in \mathcal{F}$), define the pushforward valley mass $\pi_a := \pi(V^{-1}(\{a\}))$ ($\ge 0$, $\sum_{a=1}^{M_{\mathrm{val}}} \pi_a = 1$ by finite disjoint additivity) and, with $\pi$-integrable integrand, the Bochner intra-valley dispersion $\mathcal{E}_{\mathrm{intra}}(\tau) := \int_X \|\bar{f}(x) - \bar{f}_V(V(x))\|_2^2\,\mathrm{d}\pi(x)$. Finite subadditivity and Markov's inequality bound both non-strict and strict margin-error probabilities by
\[
  \sum_{a=1}^{M_{\mathrm{val}}} \pi_a\,
    \mathbf{1}\bigl\{\gamma_{\mathrm{margin}}(\bar{f}_V(a), y_{\mathrm{val}})
      \le \gamma_{\mathrm{test}} + \Delta_{\mathrm{val}}\bigr\}
  + \frac{2}{\Delta_{\mathrm{val}}^2}\,\mathcal{E}_{\mathrm{intra}}(\tau),
\]
composing directly with the finite macro-valley good-coverage operator transfer and Poincar\'e risk ceiling on $[M_{\mathrm{val}}]$ with the exact same constants. On continuous $\mathbb{R}^d$ equipped with any Borel probability measure $\pi$, any $L_{\mathrm{eff}}$-Lipschitz predictor $\bar{f} : \mathbb{R}^d \to \mathbb{R}^C$ ($\bar{f}_V(a) := \bar{f}(x_{\mathrm{rep}}(a))$) is continuous and hence Borel measurable, so $x \mapsto \|\bar{f}(x) - \bar{f}_V(V(x))\|_2^2$ is Borel measurable and pointwise dominated by $L_{\mathrm{eff}}^2\|x - x_{\mathrm{rep}}(V(x))\|_2^2$; Bochner integrability and $\mathcal{E}_{\mathrm{intra}}(\tau) \le L_{\mathrm{eff}}^2\delta_{\mathrm{val}}^2$ therefore hold automatically from either integrable $L^2(\pi)$ valley variance ($\int\|x - x_{\mathrm{rep}}(V(x))\|_2^2\,\mathrm{d}\pi \le \delta_{\mathrm{val}}^2$) or bounded valley radius ($\|x - x_{\mathrm{rep}}(V(x))\|_2 \le \delta_{\mathrm{val}}$ everywhere, requiring zero extra integrability hypothesis). Multi-stage networks instantiate this with $L_{\mathrm{eff}} = (G_{\mathrm{out},0} + B_{\mathrm{disp}})\prod_{\ell < L} L_\sigma(G_{0,\ell} + B_{\mathrm{disp}})$.

In Proposition~\ref{prop:ch10-memorization-nontransfer}: for~\textup{(1)}, $L_1(x_{\mathrm{test}}^{(b)} - x_{\mathrm{test}}^{(a)}) = 0 \implies \Phi(x_{\mathrm{test}}^{(a)}) = \Phi(x_{\mathrm{test}}^{(b)}) \implies \min(\gamma_a, \gamma_b) \le 0$; for~\textup{(2)}, biases cancel identically in $(f(x_{\mathrm{test}}^{(a)})_{y_a} - f(x_{\mathrm{test}}^{(a)})_{y_b}) + (f(x_{\mathrm{test}}^{(b)})_{y_b} - f(x_{\mathrm{test}}^{(b)})_{y_a})$ while each sample kernel obeys $|(\alpha_{i,y_a} - \alpha_{i,y_b})w(d_i(x))| \le 2 A_{\max}\varphi_{\mathrm{tail}}(R_{\mathrm{sep}})$, summing to $\le 4 N A_{\max}\varphi_{\mathrm{tail}}(R_{\mathrm{sep}})$ and forcing $\min(\gamma_a, \gamma_b) \le 2 N A_{\max}\varphi_{\mathrm{tail}}(R_{\mathrm{sep}})$ ($\le 0$ for compactly supported $\JMk{k}$ jet-mother wavelets once $R_{\mathrm{sep}} \ge Z_{\mathrm{tail}}$). In Theorem~\ref{thm:ch18-dlap-coherence-law}, writing $E_{\mathrm{coh}} := \|\mathbb{E}_\pi[g]\|_2^2$, $E_2 := \mathbb{E}_\pi[\|g\|_2^2] > 0$, and $D_{\mathrm{Lap}} := \mathcal{E}_W(g)/(\lambda_{\max} E_2)$, the Pythagorean variance identity $E_{\mathrm{coh}} + \operatorname{Var}_\pi(g) = E_2$ combined with the Rayleigh quotient bounds $\lambda_1 \operatorname{Var}_\pi(g) \le \mathcal{E}_W(g) \le \lambda_{\max}\operatorname{Var}_\pi(g)$ ($0 < \lambda_1 \le \lambda_{\max}$) gives $0 \le D_{\mathrm{Lap}} \le 1$ and $D_{\mathrm{Lap}} \le \operatorname{Var}_\pi(g)/E_2 \le (\lambda_{\max}/\lambda_1)D_{\mathrm{Lap}}$, yielding
\[
  1 - \frac{\lambda_{\max}}{\lambda_1}\,D_{\mathrm{Lap}} \;\le\; \frac{E_{\mathrm{coh}}}{E_2} \;\le\; 1 - D_{\mathrm{Lap}},
\]
so $D_{\mathrm{Lap}} = 1 \implies E_{\mathrm{coh}}/E_2 \le 0 \implies E_{\mathrm{coh}} = 0$ ($\mathbb{E}_\pi[g] = 0$). Returning to Proposition~\ref{prop:ch10-memorization-nontransfer}\textup{(3)}, for any finite cutoff $R_{\mathrm{sep}} \ge Z_{\mathrm{tail}}$ satisfying $N\varphi_{\mathrm{tail}}(R_{\mathrm{sep}}) \le \frac{\kappa_k}{2}$ and $4 N \gamma_{\mathrm{tr}}\varphi_{\mathrm{tail}}(R_{\mathrm{sep}})/\kappa_k \le \varepsilon_{\mathrm{test}}$, setting $A_{\max} := \frac{2\gamma_{\mathrm{tr}}}{\kappa_k}$, $b = 0$, and $\alpha_{s,c} := A_{\max}\operatorname{sign}(\Delta_h^{(k)}\sigma(z_*))\,\mathbf{1}\{c = y_{\mathrm{tr}}^{(s)}\}$ ($|\alpha_{s,c}| \le A_{\max}$) yields diagonal training contribution $(\alpha_{s,y_{\mathrm{tr}}^{(s)}} - \alpha_{s,c})\Delta_h^{(k)}\sigma(z_*) \ge 2\gamma_{\mathrm{tr}}$ against off-diagonal interference $\le (N-1)A_{\max}\varphi_{\mathrm{tail}}(R_{\mathrm{sep}}) \le \gamma_{\mathrm{tr}}$, achieving training margin $\ge \gamma_{\mathrm{tr}}$ at every separated sample $d_s(x_{\mathrm{tr}}^{(s)}) = z_* \in S_{\mathrm{active}}$ ($|d_s(x_{\mathrm{tr}}^{(s')})| \ge R_{\mathrm{sep}}$, $s \neq s'$) while capping unseen test pairs separated by $R_{\mathrm{sep}}$ at $\min(\gamma_a, \gamma_b) \le 2 N A_{\max}\varphi_{\mathrm{tail}}(R_{\mathrm{sep}}) \le \varepsilon_{\mathrm{test}}$ ($\le 0$ whenever $\varphi_{\mathrm{tail}}(R_{\mathrm{sep}}) = 0$) by~\textup{(2)}. \hfill$\blacksquare$

\paragraph{Proof of Propositions~\ref{prop:ch16-effective-lipschitz-borel}, \ref{prop:ch16-wall2-eintra}, \ref{prop:ch16-t0-perron-discharge}, and~\ref{prop:ch16-snr-bridge}.}
\begin{enumerate}[label=\textup{(\arabic*)},leftmargin=2em,itemsep=2pt,topsep=2pt]
  \item \emph{Proposition~\ref{prop:ch16-effective-lipschitz-borel} (minimal Bregman effective-Lipschitz closure: Bochner optimality vs.\ pairwise Jensen):} On any Borel macro-valley $V_a$ with population law $\pi_a := \pi(\cdot \mid V_a)$ and empirical law $\mu_a := \mu_\omega(\cdot \mid V_a)$, the population conditional mean $\bar{f}_V^\pi(a) := \mathbb{E}_{\pi_a}[\bar{f}_{\theta_\tau}]$ is the unique $L^2(\pi_a)$ orthogonal-projection minimizer, so for any constant vector $v \in \mathbb{R}^C$ (in particular $v = \bar{f}_{\theta_\tau}(\bar{x}_a^\pi)$), $\mathbb{E}_{\pi_a}[\|\bar{f}_{\theta_\tau}(x) - \bar{f}_V^\pi(a)\|_2^2] \le \mathbb{E}_{\pi_a}[\|\bar{f}_{\theta_\tau}(x) - v\|_2^2] \le L_{\mathrm{eff}}(\tau)^2\mathrm{Var}_{\pi_a}(x)$, yielding $\mathcal{E}_{\mathrm{intra}}(\tau;\, \bar{f}_V^\pi) \le L_{\mathrm{eff}}(\tau)^2\delta_{\mathrm{val}}^2$. For the empirical mean $\hat{f}_V^\mu(a) := \mathbb{E}_{\mu_a}[\bar{f}_{\theta_\tau}]$, Bochner--Jensen over $(x, x') \sim \pi_a \otimes \mu_a$ yields $\mathbb{E}_{\pi_a}[\|\bar{f}_{\theta_\tau}(x) - \hat{f}_V^\mu(a)\|_2^2] \le L_{\mathrm{eff}}(\tau)^2(\mathrm{Var}_{\pi_a}(x) + \mathrm{Var}_{\mu_a}(x) + \|\bar{x}_a^\pi - \hat{x}_a^\mu\|_2^2)$, yielding $\mathcal{E}_{\mathrm{intra}}(\tau;\, \hat{f}_V^\mu) \le L_{\mathrm{eff}}(\tau)^2\delta_{\mathrm{val},\mathrm{mix}}^2$ (exact Jensen prefactor~$1$) and bias-shift separation $\mathcal{E}_{\mathrm{intra}}(\tau;\, \hat{f}_V^\mu) = \mathcal{E}_{\mathrm{intra}}(\tau;\, \bar{f}_V^\pi) + \sum_{a=1}^{M_{\mathrm{val}}}\pi(V_a)\|\bar{f}_V^\pi(a) - \hat{f}_V^\mu(a)\|_2^2$. Supporting Lemma~\ref{prop:ch10-energy-ceiling-and-dissipation}\textup{(1)} (or Lemma~\ref{lem:ch15-three-way-split-budget}\textup{(3)}) bounds stopped stage norms by $\hat{\Lambda}_\ell(\tau)$, cancelling $\sqrt{m_1}$ against $m_L^{-1/2}$ identically in $L_{\mathrm{eff}}(\tau)$.
  \item \emph{Proposition~\ref{prop:ch16-wall2-eintra} (anisotropic $2 \times 2$ Perron-cone spatial filter, global $M_{\mathrm{wc}}$, and $\varepsilon_{\mathrm{floor}}^{\mathrm{aniso}}$):} Define the width-normalized stagewise envelopes (for $2 \le \ell \le L$)
  \begin{align*}
    a_\ell &\;:=\; \alpha_{\mathrm{skip},\ell} + \beta_{\mathrm{skip},\ell}\,L_\sigma\sqrt{\frac{m_{\ell-1}}{m_\ell}}\,\|A_\ell(\tau) Q_{\ell-1}\|_{\mathrm{op}}, \\
    c_{\mathrm{trans}} &\;:=\; \max_{2 \le \ell \le L}\Bigl(\alpha_{\mathrm{skip},\ell}
      + \beta_{\mathrm{skip},\ell}\,L_\sigma\sqrt{\frac{m_{\ell-1}}{m_\ell}}\,
      \|A_\ell^{\mathrm{trans}}(\tau)\|_{\mathrm{op}}\Bigr), \\
    b &\;:=\; \max_{2 \le \ell \le L}\beta_{\mathrm{skip},\ell}\,L_\sigma\sqrt{\frac{m_{\ell-1}}{m_\ell}}\,\|A_\ell(\tau) Q_{\ell-1}\|_{\mathrm{op}},
  \end{align*}
  and set $a := \max_{2 \le \ell \le L} a_\ell$. Splitting $\Delta h_{\ell-1} = \Delta h_{\parallel,\ell-1} + \Delta h_{\perp,\ell-1}$ on $Q_{\ell-1}$ and invoking $(U_{\mathrm{coh},\ell}(\tau) Q_{\ell-1}^\top)\Pi_{Q_{\ell-1}}^\perp = 0$ (Theorem~\ref{prop:ch10-deep-closure-phase}\textup{(1)}) yields the $2 \times 2$ recursion $(\delta_{\parallel,\ell}, \delta_{\perp,\ell})^\top \le \bigl(\begin{smallmatrix} a & \eta_{\mathrm{c}} \\ b & c_{\mathrm{trans}} \end{smallmatrix}\bigr)(\delta_{\parallel,\ell-1}, \delta_{\perp,\ell-1})^\top$. \emph{Global worst-case filter $M_{\mathrm{wc}}$ and $\varepsilon_{\mathrm{floor}}^{\mathrm{aniso}}$:} Because $Q_{\ell-1}^\top \Delta h_{\perp,\ell-1} = 0$ annihilates $U_{\mathrm{coh},\ell}(\tau) Q_{\ell-1}^\top$ for \emph{every} pair $(x, x') \in \mathbb{R}^d \times \mathbb{R}^d$ and every secant entry obeys $|s_{\ell,j}(x, x')| \le L_\sigma$ (or $\le L_\sigma + \varepsilon_{\mathrm{dip}}$ for $\JMk{k_*}^{\mathrm{qm}}(\varepsilon_{\mathrm{dip}})$), we obtain $\eta_{\mathrm{c}} \le c_{\mathrm{trans}}$ globally on $\mathbb{R}^d \times \mathbb{R}^d$, defining $M_{\mathrm{wc}} := \bigl(\begin{smallmatrix} a & c_{\mathrm{trans}} \\ b & c_{\mathrm{trans}} \end{smallmatrix}\bigr)$ with zero bulk-pair premise and discharging Phase-II's $V_{\mathrm{feat}}^{\mathrm{II}}$ cap~\eqref{eq:v-feat-ii-cap} and the anisotropic floor $\varepsilon_{\mathrm{floor}}^{\mathrm{aniso}}(\tau) := \max\bigl(8\Lambda_W^{\mathrm{II}}\sqrt{V_{\mathrm{feat}}^{\mathrm{II}}},\;\allowbreak 3\|\widetilde{W}_{\mathrm{out}}(\tau)\|_{\mathrm{op}}^2(1 + K_{\max}/\lambda_{\mathrm{tr}})\allowbreak\frac{\mathcal{E}_{\mu,W}(\tilde{h}_L(\cdot;\tau))}{m_L\lambda_{\mathrm{tr}}}\bigr)$ pathwise at each visited iterate $\theta_e \in \mathcal{B}_{\mathrm{II}}$.

  \emph{Rational Lyapunov cone $\Phi_\ell^{\mathrm{ub}}$ and sharp Perron boundary (respecting $\lambda_{\mathrm{coh}} \le a$):} For $M = \bigl(\begin{smallmatrix} a & \eta_{\mathrm{c}} \\ b & c_{\mathrm{trans}} \end{smallmatrix}\bigr)$ ($a, b, \eta_{\mathrm{c}}, c_{\mathrm{trans}} \ge 0$) and any rational (or real) envelope $\lambda_{\mathrm{ub}} > \max(a, c_{\mathrm{trans}})$ satisfying $b\eta_{\mathrm{c}} \le (\lambda_{\mathrm{ub}} - a)(\lambda_{\mathrm{ub}} - c_{\mathrm{trans}})$, put $w_{\mathrm{ub}} := \frac{\eta_{\mathrm{c}}}{\lambda_{\mathrm{ub}} - c_{\mathrm{trans}}} \ge 0$. Directly by rational arithmetic (zero square roots), $a + w_{\mathrm{ub}} b \le \lambda_{\mathrm{ub}}$ and $\eta_{\mathrm{c}} + w_{\mathrm{ub}} c_{\mathrm{trans}} = \lambda_{\mathrm{ub}} w_{\mathrm{ub}}$, so $\Phi_\ell^{\mathrm{ub}} := \delta_{\parallel,\ell} + w_{\mathrm{ub}}\delta_{\perp,\ell}$ contracts in one step as $\Phi_\ell^{\mathrm{ub}} \le (a + w_{\mathrm{ub}} b)\delta_{\parallel,\ell-1} + (\eta_{\mathrm{c}} + w_{\mathrm{ub}} c_{\mathrm{trans}})\delta_{\perp,\ell-1} \le \lambda_{\mathrm{ub}}\Phi_{\ell-1}^{\mathrm{ub}}$ and iterates to $\delta_{\parallel,\ell} \le \Phi_\ell^{\mathrm{ub}} \le \lambda_{\mathrm{ub}}^{\ell-1}\Phi_1^{\mathrm{ub}}$. Unrolling $\delta_{\perp,\ell} \le b\delta_{\parallel,\ell-1} + c_{\mathrm{trans}}\delta_{\perp,\ell-1}$ via the finite geometric sum $\sum_{j=0}^{L-2} c_{\mathrm{trans}}^j \lambda_{\mathrm{ub}}^{L-2-j} = \frac{\lambda_{\mathrm{ub}}^{L-1} - c_{\mathrm{trans}}^{L-1}}{\lambda_{\mathrm{ub}} - c_{\mathrm{trans}}} \le \frac{\lambda_{\mathrm{ub}}^{L-1}}{\lambda_{\mathrm{ub}} - c_{\mathrm{trans}}}$ yields $\delta_{\perp,L} \le c_{\mathrm{trans}}^{L-1}\delta_{\perp,1} + \frac{b}{\lambda_{\mathrm{ub}} - c_{\mathrm{trans}}}\lambda_{\mathrm{ub}}^{L-1}\Phi_1^{\mathrm{ub}}$; squaring via $(u + v)^2 \le 2 u^2 + 2 v^2$ and inserting $\delta_{\perp,1}^2 \le 2(b_1^2\delta_\parallel^2 + \hat{c}_{\mathrm{trans},1}^2\delta_\perp^2)$ gives the $2$-prefactor pure-transverse bound ($\eta_{\mathrm{c}} = 0, b_1 = 0$) and the exact $4/4/8$ finite-$L$ bound of Proposition~\ref{prop:ch16-wall2-eintra}\textup{(1)} (with $\lambda_{\mathrm{coh}}^{-2}$ attached to both main and $\eta_{\mathrm{c}}^2$ cross-leak terms). At the sharp boundary equality $b\eta_{\mathrm{c}} = (\lambda_+^{\mathrm{Per}} - a)(\lambda_+^{\mathrm{Per}} - c_{\mathrm{trans}})$, the quadratic root $\lambda_+^{\mathrm{Per}} = \frac{1}{2}(a + c_{\mathrm{trans}} + \sqrt{(a - c_{\mathrm{trans}})^2 + 4 b\eta_{\mathrm{c}}}) \ge \max(a, c_{\mathrm{trans}})$ (strictly exceeding $c_{\mathrm{trans}}$ when $a > c_{\mathrm{trans}}$ or $b\eta_{\mathrm{c}} > 0$) specializes $\Phi_\ell^{\mathrm{ub}}$ to $\Phi_\ell^{\mathrm{Per}}$; when $a > c_{\mathrm{trans}}$, rationalizing the square root yields the two-sided bracket
  \[
    a \;\le\; \lambda_+^{\mathrm{Per}} \;\le\; a + \frac{b\,\eta_{\mathrm{c}}}{a - c_{\mathrm{trans}}},
  \]
  and factoring $p(\lambda_{\mathrm{ub}}) = (\lambda_{\mathrm{ub}} - \lambda_+^{\mathrm{Per}})(\lambda_{\mathrm{ub}} - \lambda_-)$ gives~\eqref{eq:ch16-perron-equiv}. By operator-norm submultiplicativity ($\lambda_{\mathrm{coh}} \le a$), directional separation requires \emph{only} $0 \le c_{\mathrm{trans}} < \lambda_{\mathrm{coh}}$ (never the impossible $\lambda_{\mathrm{coh}} > a$). Concretely, at $a = 0.90$, $b = 0.90$, $c_{\mathrm{trans}} = 0.21$, $\lambda_{\mathrm{coh}} = 0.80$, and $\eta_{\mathrm{c}} = 0.01$, we have $0 \le c_{\mathrm{trans}} < \lambda_{\mathrm{coh}} \le a$ and $a = 0.90 \le \lambda_+^{\mathrm{Per}} \approx 0.9128 \le 0.9130 = a + \frac{b\eta_{\mathrm{c}}}{a - c_{\mathrm{trans}}}$. Because the resulting bound $m_L^{-1}\|\tilde{h}_L(x) - \tilde{h}_L(x')\|_2^2 = \delta_{\parallel,L}^2 + \delta_{\perp,L}^2 \le C_\parallel(\tau)\|x_\parallel - x'_\parallel\|_2^2 + C_\perp(\tau)\|x_\perp - x'_\perp\|_2^2$ holds pointwise for every $(x, x') \in \mathbb{R}^d \times \mathbb{R}^d$ (globally under $M_{\mathrm{wc}}$, or on $E_{\mathrm{bulk}}^{\mathrm{pt}} \times E_{\mathrm{bulk}}^{\mathrm{pt}}$ under $\eta_{\mathrm{c},0}$), Tonelli's theorem and integration against $K_c(x, x')\,\mathrm{d}\mu_c(x)\,\mathrm{d}\nu_c(x') \ge 0$ directly yield $m_L^{-1}\mathcal{E}_{\mu_c,\nu_c}(\tilde{h}_L) \le C_\parallel(\tau)\mathcal{E}_{\mu_c,\nu_c}(x_\parallel) + C_\perp(\tau)\mathcal{E}_{\mu_c,\nu_c}(x_\perp)$ (and, summing across pure-label valleys, the corresponding bound on $m_L^{-1}\mathcal{E}_{\mu,W}(\tilde{h}_L)$ in Definition~\ref{def:ch16-anisotropic-floor}). Explicitly, in the pure-transverse case $\eta_{\mathrm{c}} = b_1 = 0$, $m_L^{-1}\mathcal{E}_{\mathrm{intra}}^{\mathrm{feat}}(\tau) \le 2\hat{c}_{\mathrm{trans},1}^2 c_{\mathrm{trans}}^{2(L-1)}\delta_\perp^2 + 2 E_\parallel(\tau)$, where
  \[
    E_\parallel(\tau)
    \;\le\;
    (L+1)\hat{c}_{\mathrm{trans},1}^2 c_{\mathrm{trans}}^{2(L-1)}\delta_\parallel^2
    + (L+1)\sum_{\ell=1}^L c_{\mathrm{trans}}^{2(L-\ell)}\beta_{\mathrm{skip},\ell}^2(L_\sigma B_{\mathrm{coh},\ell})^2 E_{\parallel,\ell-1},
  \]
  with $\beta_{\mathrm{skip},\ell} = 1$ on plain stacks, coherent-shear cap $B_{\mathrm{coh},\ell} \ge \|\tilde{U}_{\mathrm{coh},\ell}(\tau)\|_{\mathrm{op}}$, $E_{\parallel,0} := \delta_\parallel^2$, and stage-$\ell$ RMS-normalized parallel dispersion $E_{\parallel,\ell} :=\allowbreak \mathbb{E}_{x\sim\pi}\bigl[\|Q_\ell^\top(\hat{h}_\ell(x) -\allowbreak \hat{h}_\ell(x_{\mathrm{rep}}(V(x))))\|_2^2\bigr]$ ($\ell \ge 1$) absorbed into $C_\parallel(\tau)$ upon dividing by $\lambda_{\mathrm{coh}}^{2L}$, while $\kappa_{\mathrm{out}}^2 :=\allowbreak m_L\|P_C W_{\mathrm{out}}(\tau)\|_{\mathrm{op}}^2/\allowbreak\sigma_{\min}(W_{\mathrm{out},\mathrm{coh}})^2$ scales the readout prefactor under simplex calibration.

  \item \emph{Proposition~\ref{prop:ch16-t0-perron-discharge} (scoped $t = 0$ discharge on bare uncentered plain stacks, $2 \le \ell \le L$):} Restrict to bare uncentered plain stacks ($\alpha_{\mathrm{skip},\ell} = 0$, $\beta_{\mathrm{skip},\ell} = 1$, $m_{\ell-1} = m_\ell$, $S_\ell^{\mathrm{fix}} = 0$, $2 \le \ell \le L$), where $Q_{\ell-1}$ spans $\mathrm{col}(V_{\ell-1}(0)) = \mathrm{col}(A_\ell(0)^\top Q_\ell)$ so that $Q_\ell^\top A_\ell(0) P_{Q_{\ell-1}^\perp} = 0$ identically. On $\Omega_{\mathrm{good}}$, $c_{\mathrm{trans}} \le c_{\mathrm{trans},0} + L_\sigma B_{\mathrm{res},\max}$ ($c_{\mathrm{trans},0} = 4\sigma_{\mathrm{hid}} L_\sigma$, $B_{\mathrm{res},\max} := \max_{2 \le \ell \le L} B_{\mathrm{res},\ell}^{\mathrm{I}} + B_{\mathrm{hid},2}^{\mathrm{II}}$). Splitting $D_\ell(x, x') = s_{\mathrm{anchor}} I_{m_\ell} + (D_\ell(x, x') - s_{\mathrm{anchor}} I_{m_\ell})$ inside $Q_\ell^\top D_\ell(x, x') A_\ell^{\mathrm{trans}}(\tau_{\mathrm{ep}})\Delta h_{\perp,\ell-1}$ annihilates $s_{\mathrm{anchor}} Q_\ell^\top A_\ell(0)\Delta h_{\perp,\ell-1} = 0$, bounds residual drift by $(L_\sigma + \varepsilon_{\mathrm{dip}}) B_{\mathrm{res},\max}$ (since $|s_{\ell,j}(x, x')| \le L_\sigma + \varepsilon_{\mathrm{dip}}$ and $|s_{\ell,j}(x, x') - s_{\mathrm{anchor}}| \le L_\sigma + \varepsilon_{\mathrm{dip}}$ everywhere for $\sigma \in \JMk{k_*}^{\mathrm{qm}}(\varepsilon_{\mathrm{dip}})$ with $s_{\mathrm{anchor}} \in [-\varepsilon_{\mathrm{dip}}, L_\sigma]$), and bounds the pointwise outlier block $S_\ell(x, x')$ ($|S_\ell(x, x')| \le |S_\ell^{\mathrm{pt}}(x)| + |S_\ell^{\mathrm{pt}}(x')| \le \rho_{\mathrm{out}}^{\mathrm{pt}} m_\ell$ on $E_{\mathrm{bulk}}^{\mathrm{pt}} \times E_{\mathrm{bulk}}^{\mathrm{pt}}$) by Cauchy--Schwarz as $(L_\sigma + \varepsilon_{\mathrm{dip}})\,\|P_{S_\ell} Q_\ell\|_{\mathrm{op}}\|A_\ell(0)\|_{\mathrm{op}}$. Specifically, \textup{(i)}~at readout hop $\ell = L$ ($P_C W_{\mathrm{out}}(0) = B_C W_3(0)$, Rademacher entries $|v_{L,a,j}| = \sigma_{\mathrm{out}}/\sqrt{m_L}$, $G_L \succeq \frac{1}{3}\sigma_{\mathrm{out}}^2 I_{r_{\mathrm{task}}}$), $\|P_{S_L} Q_L\|_{\mathrm{op}} \le \sqrt{3 r_{\mathrm{task}}}\,\rho_{\mathrm{out}}^{1/2}$; and \textup{(ii)}~at interior hops $1 \le \ell < L$ (strictly from $\Omega_{\mathrm{good}}$'s $33\,\mathcal{H}_{\mathrm{sub}}(\rho_{\mathrm{out}})$ subset bound and $G_\ell \succeq \frac{1}{3}\mathrm{scale}_\ell^2 I_{r_{\mathrm{task}}}$), $\|P_{S_\ell} Q_\ell\|_{\mathrm{op}} \le \sqrt{99\,r_{\mathrm{task}}\,\mathcal{H}_{\mathrm{sub}}(\rho_{\mathrm{out}})}$ (implying $\le \sqrt{333 r_{\mathrm{task}}}\,\rho_{\mathrm{out}}^{1/4}$ since $99\,\mathcal{H}_{\mathrm{sub}}(\rho) < 333\sqrt{\rho}$).
  On the active bulk $U_\ell(x, x') = [m_\ell] \setminus S_\ell(x, x')$, defining the activation secant $s_\sigma(z, z') := (\sigma(z) - \sigma(z'))/(z - z')$ for $z \neq z'$ ($s_\sigma(z, z) := s_{\mathrm{anchor}}$), any active-window secant variation envelope $\varepsilon_{\mathrm{sec},U} \ge 0$ bounding $|s_\sigma(z, z') - s_{\mathrm{anchor}}| \le \varepsilon_{\mathrm{sec},U}$ across $z, z' \in [z_2 - r_{\mathrm{act}},\, z_2 + r_{\mathrm{act}}]$ contributes at most $\|A_\ell(0)\|_{\mathrm{op}}\varepsilon_{\mathrm{sec},U} \le 4\sigma_{\mathrm{hid}}\varepsilon_{\mathrm{sec},U}$ (concrete activation instances from Chapter~\ref{sec:ch2} furnish exact $(\varepsilon_{\mathrm{dip}}, \varepsilon_{\mathrm{sec},U})$ values---for example, $\varepsilon_{\mathrm{sec},U} = 0$ whenever $\sigma$ is affine on $[z_2 - r_{\mathrm{act}}, z_2 + r_{\mathrm{act}}]$). Combining the three blocks under frame coherence $\max_j\|Q_\ell^\top e_j\|_2 \le \mu_Q/\sqrt{m_\ell}$ and $\kappa_{\mathrm{sec}} := 4\sigma_{\mathrm{hid}}\mu_Q$ yields the pure~\textup{(\textbf{M2})} active-window cross-leakage envelope $\eta_{\mathrm{c}} \le \eta_{\mathrm{c},0} := (L_\sigma + \varepsilon_{\mathrm{dip}})(B_{\mathrm{res},\max} + \kappa_{\mathrm{sec}}\sqrt{\rho_{\mathrm{out}}^{\mathrm{pt}}}) + 4\sigma_{\mathrm{hid}}\varepsilon_{\mathrm{sec},U}$ on $E_{\mathrm{bulk}}^{\mathrm{pt}} \times E_{\mathrm{bulk}}^{\mathrm{pt}}$ (using the exact active-bulk frame-coherence bounds above at $\rho_{\mathrm{out}}^{\mathrm{pt}} = \rho_{\mathrm{out}}$, with explicit $L^2(\pi)$-Markov bulk-tail closure from Lemma~\ref{lem:ch16-l2-markov-bulk-tail}), and falls back globally on $\mathbb{R}^d \times \mathbb{R}^d$ to the unconditional worst-case envelope $M_{\mathrm{wc}}$ ($\eta_{\mathrm{c}} = c_{\mathrm{trans}}$, zero bulk event needed). By monotonicity of $\lambda_+^{\mathrm{Per}}$,~\eqref{eq:ch16-t0-perron-discharge} discharges $\lambda_+^{\mathrm{Per}} < \lambda_{\mathrm{ub}}$ deterministically whenever $\lambda_{\mathrm{ub}} > \max(a, c_{\mathrm{trans},0} + L_\sigma B_{\mathrm{res},\max})$.
  \item \emph{Proposition~\ref{prop:ch16-snr-bridge} ($0$-homogeneous $\mathrm{SNR}_T^{-1}$ bridge):} Under $P_C W_{\mathrm{out}}(\tau) = B_C V_{\mathrm{out}}^\top$ with class-head coercivity $u^\top(B_C^\top B_C)u \ge c_{\mathrm{head}}\|B_C\|_F^2\|u\|_2^2$ (e.g.\ $B_C^\top B_C = I_{r_{\mathrm{task}}}$, $c_{\mathrm{head}} = 1/r_{\mathrm{task}}$), $\mathcal{E}_{\mathrm{intra}}(\tau) \le \|P_C W_{\mathrm{out}}(\tau)\|_F^2\,\allowbreak\mathcal{E}_{\mathrm{intra}}^{\mathrm{feat}}(\tau)$. If $B_C = 0$ then $P_C W_{\mathrm{out}}(\tau) = 0$ and the bound is trivial; otherwise taking the trace of $B_C^\top B_C \succeq c_{\mathrm{head}}\|B_C\|_F^2 I_{r_{\mathrm{task}}}$ yields $\|B_C\|_F^2 = \tr(B_C^\top B_C) \ge r_{\mathrm{task}} c_{\mathrm{head}}\|B_C\|_F^2$, so $r_{\mathrm{task}} c_{\mathrm{head}} \le 1$. Write $V := V_{\mathrm{out}}$, $H := H_{L,\mathrm{coh}}(\tau)$, $G_V := V^\top V$, and $A := G_{L,\mathrm{coh}}(\tau) = H^\top H$, with Loewner sandwiches $\mu_V I_{r_{\mathrm{task}}} \preceq G_V \preceq \Lambda_V I_{r_{\mathrm{task}}}$ and $\mu_H I_{r_{\mathrm{task}}} \preceq A \preceq \Lambda_H I_{r_{\mathrm{task}}}$ ($0 < \mu_V \le \Lambda_V$, $0 < \mu_H \le \Lambda_H$, $\kappa_V^2 := \Lambda_V/\mu_V$, $\kappa_H^2 := \Lambda_H/\mu_H$). We give a purely rational ordered-field proof via Chapter~\ref{sec:ratchet-flow-semigroup}'s Sequential Schur Heights (Definition~\ref{def:ch10-sequential-schur}) with zero thin QR, polar decomposition, singular values, or square roots. Set the symmetric idempotent projectors $P_H := H A^{-1} H^\top$ and $P_V := V G_V^{-1} V^\top$, and let $K := V^\top P_H V = (V^\top H) A^{-1}(H^\top V)$. Since $A \succ 0$, $\det(V^\top H) \neq 0$, and $P_H^2 = P_H = P_H^\top$, every $z \in \mathbb{R}^{r_{\mathrm{task}}}$ obeys $z^\top G_V z - z^\top K z = \|V z\|_2^2 - \|P_H V z\|_2^2 = \|(I_{m_L} - P_H) V z\|_2^2 \ge 0$, whence $0 \prec K \preceq G_V$ and $\det K = (\det(V^\top H))^2/\det A = \rho_{\mathrm{align},VH}(\tau)\det G_V$. Fix any nonzero $w \in \mathbb{R}^{r_{\mathrm{task}}}$, extend $v_1 := w$ to a basis $(v_1, \tilde{v}_2, \dots, \tilde{v}_{r_{\mathrm{task}}})$ of $\mathbb{R}^{r_{\mathrm{task}}}$, and apply \emph{unnormalized} Gram--Schmidt with respect to $\langle x, y\rangle_{G_V} := x^\top G_V y$ (setting $v_k := \tilde{v}_k - \sum_{j=1}^{k-1} \frac{v_j^\top G_V \tilde{v}_k}{v_j^\top G_V v_j} v_j$, dividing solely by squared norms $d_j := v_j^\top G_V v_j > 0$ with zero square roots) to form an invertible matrix $M = [v_1, \dots, v_{r_{\mathrm{task}}}]$ satisfying $M^\top G_V M = \mathrm{diag}(d_1, \dots, d_{r_{\mathrm{task}}})$ ($d_1 = w^\top G_V w$). Putting $\widetilde{K} := M^\top K M$ gives $0 \prec \widetilde{K} \preceq M^\top G_V M$, $\det\widetilde{K} = (\det M)^2\det K = \rho_{\mathrm{align},VH}(\tau)\prod_{k=1}^{r_{\mathrm{task}}} d_k$, $S_1(\widetilde{K}) = w^\top K w$, and $0 < S_k(\widetilde{K}) \le \widetilde{K}_{kk} = v_k^\top K v_k \le v_k^\top G_V v_k = d_k$ for every $2 \le k \le r_{\mathrm{task}}$ (evaluating $u = 0$ in Definition~\ref{def:ch10-sequential-schur}). Hence
  \[
    \rho_{\mathrm{align},VH}(\tau)\,(w^\top G_V w)\prod_{k=2}^{r_{\mathrm{task}}} d_k
    \;=\; \det\widetilde{K}
    \;=\; (w^\top K w)\prod_{k=2}^{r_{\mathrm{task}}} S_k(\widetilde{K})
    \;\le\; (w^\top K w)\prod_{k=2}^{r_{\mathrm{task}}} d_k
  \]
  (empty product~$1$ at $r_{\mathrm{task}} = 1$). Cancelling $\prod_{k=2}^{r_{\mathrm{task}}} d_k > 0$ yields $V^\top P_H V \succeq \rho_{\mathrm{align},VH}(\tau)\,G_V$, and swapping $V \leftrightarrow H$ symmetrically yields $H^\top P_V H \succeq \rho_{\mathrm{align},VH}(\tau)\,A$. Next, setting $\Delta_H := A - \mu_H I_{r_{\mathrm{task}}} \succeq 0$, the polynomial identity $A^2 - \mu_H A = \mu_H\Delta_H + \Delta_H^\top\Delta_H \succeq 0$ conjugated by $H A^{-1}$ and $A^{-1} H^\top$ gives $H H^\top \succeq \mu_H P_H$ (and identically $V V^\top \succeq \mu_V P_V$). Two symmetric trace bounds follow directly: first, using $\tr A \le r_{\mathrm{task}}\Lambda_H$ and $r_{\mathrm{task}} c_{\mathrm{head}} \le 1$,
  \begin{align*}
    \|P_C W_{\mathrm{out}}(\tau) H\|_F^2
    &\;=\; \tr(B_C V^\top H H^\top V B_C^\top)
    \;\ge\; \mu_H\,\tr(B_C V^\top P_H V B_C^\top) \\
    &\;\ge\; \mu_H\,\rho_{\mathrm{align},VH}(\tau)\,\|P_C W_{\mathrm{out}}(\tau)\|_F^2 \\
    &\;\ge\; \frac{c_{\mathrm{head}}\,\rho_{\mathrm{align},VH}(\tau)}{\kappa_H^2}\,\|P_C W_{\mathrm{out}}(\tau)\|_F^2\,\tr A;
  \end{align*}
  and second, using $\tr((B_C^\top B_C - c_{\mathrm{head}}\|B_C\|_F^2 I_{r_{\mathrm{task}}}) V^\top H H^\top V) \ge 0$ (as both factors are PSD, cf.\ Theorem~\ref{prop:ch10-matrix-amgm-and-pinching}\textup{(1)}) and $\|P_C W_{\mathrm{out}}(\tau)\|_F^2 = \tr(B_C G_V B_C^\top) \le \Lambda_V\|B_C\|_F^2$,
  \begin{align*}
    \|P_C W_{\mathrm{out}}(\tau) H\|_F^2
    &\;\ge\; c_{\mathrm{head}}\|B_C\|_F^2\,\tr(H^\top V V^\top H)
    \;\ge\; c_{\mathrm{head}}\mu_V\|B_C\|_F^2\,\tr(H^\top P_V H) \\
    &\;\ge\; c_{\mathrm{head}}\mu_V\rho_{\mathrm{align},VH}(\tau)\|B_C\|_F^2\,\tr A \\
    &\;\ge\; \frac{c_{\mathrm{head}}\,\rho_{\mathrm{align},VH}(\tau)}{\kappa_V^2}\,\|P_C W_{\mathrm{out}}(\tau)\|_F^2\,\tr A.
  \end{align*}
  Taking the tighter of the two bounds yields
  \[
    \|P_C W_{\mathrm{out}}(\tau) H_{L,\mathrm{coh}}(\tau)\|_F^2
    \;\ge\; \frac{c_{\mathrm{head}}\,\rho_{\mathrm{align},VH}(\tau)}{\min(\kappa_V^2,\,\kappa_H^2)}\,
            \|P_C W_{\mathrm{out}}(\tau)\|_F^2\,\tr G_{L,\mathrm{coh}}(\tau).
  \]
  Setting $\rho_{\mathrm{align}}^{\mathrm{eff}} := c_{\mathrm{marg}} c_{\mathrm{head}}\rho_{\mathrm{align},VH}/\min(\kappa_V^2, \kappa_H^2)$ under $c_{\mathrm{marg}}\|P_C W_{\mathrm{out}}(\tau) H_{L,\mathrm{coh}}(\tau)\|_F^2 \le (\gamma_{\mathrm{tr}} - \gamma_{\mathrm{test}})^2$ and $\Delta_{\mathrm{val}} := \theta_{\mathrm{split}}(\gamma_{\mathrm{tr}} - \gamma_{\mathrm{test}})$ ($\theta_{\mathrm{split}} \in (0, 1]$; $\theta_{\mathrm{split}} = 1$ at unimodal $M_{\mathrm{val}} = C$) cancels $\|P_C W_{\mathrm{out}}(\tau)\|_F^2$ identically to yield $\frac{2}{\Delta_{\mathrm{val}}^2}\mathcal{E}_{\mathrm{intra}}(\tau) \le \frac{2}{\theta_{\mathrm{split}}^2\,\rho_{\mathrm{align}}^{\mathrm{eff}}}\,\mathrm{SNR}_T^{-1}$. \emph{Derived readout factorization from Bregman nullspace invariance:} Whenever $P_C W_{\mathrm{out}}(0) = B_0 H_{L,\mathrm{coh}}^\top$ (e.g.\ $W_{\mathrm{out}}(0) = 0$) and every feature matrix along $t < \tau$ has rows in $\mathrm{col}(H_{L,\mathrm{coh}}(\tau))$, each centered readout update preserves $P_C W_{\mathrm{out}}(t) = B_t H_{L,\mathrm{coh}}^\top$, discharging $V_{\mathrm{out}} = H_{L,\mathrm{coh}}$ and $\rho_{\mathrm{align},VH}(\tau) = 1$ automatically. \hfill$\blacksquare$
\end{enumerate}

\paragraph{Proof of Lemmas~\ref{lem:ch16-macro-valley-sample-cert} and~\ref{lem:ch16-l2-markov-bulk-tail} and Corollary~\ref{cor:ch16-end-to-end-ratchet}.}
For Lemma~\ref{lem:ch16-macro-valley-sample-cert} and Corollary~\ref{cor:ch16-end-to-end-ratchet}\textup{(1)}, by independence of $\omega_{\mathrm{data}} \sim \pi^{\otimes N}$ and $\omega_{\mathrm{init}} \in \Omega_{\mathrm{rad}}$, form the six-event data intersection under~\eqref{eq:ch16-nmin-macro},
\[
  N \;\ge\; N_{\min}^{\mathrm{macro}}
  \;:=\; \max\!\Biggl(\Bigl\lceil\frac{12}{\pi_{\min,\pi}}\log\frac{4 C}{\delta_{\mathrm{data}}}\Bigr\rceil,\;\;
                     \Bigl\lceil\frac{250\,\sigma_{\parallel,\pi}^2}{\pi_{\min,\pi}\,\delta_{\mathrm{data}}\,\sigma_{\min}(X_{\mathrm{val}}(\pi))^2}\Bigr\rceil\Biggr)
\]
(replacing $\sigma_{\parallel,\pi}^2$ by $\sigma_{\parallel,\pi}^2 + \sigma_{\perp,\pi}^2$ if $U_{\mathrm{task}}(\pi) \not\subseteq U_{\mathrm{low}}$), with failure budget $\delta_{\mathrm{data}} = (\frac{1}{2} + 5\cdot\frac{1}{10})\delta_{\mathrm{data}}$:
\begin{enumerate}[label=\textup{(E\arabic*)},leftmargin=2.4em,itemsep=1pt,topsep=1pt]
  \item \emph{Macro-valley coverage ($\le \frac{1}{2}\delta_{\mathrm{data}}$):} Finite-product multiplicative Chernoff (Lemma~\ref{lem:ch16-macro-valley-concentration}\textup{(2)}, tilts $u = \frac{2}{5}, -\frac{2}{3}$) yields $\mu_{\omega_{\mathrm{data}}}(V_c) \in [\frac{1}{2}, \frac{3}{2}]\pi_{\mathrm{val}}(c)$ for all $c \in [C]$, with failure $\le 2 C e^{-N\pi_{\min,\pi}/12} \le \frac{1}{2}\delta_{\mathrm{data}}$.
  \item \emph{Global second moment ($\le \frac{1}{10}\delta_{\mathrm{data}}$):} Markov yields $\frac{1}{N}\sum_{s=1}^N \|x_s\|_2^2 \le \frac{10}{\delta_{\mathrm{data}}} R_{X,\pi}^2 =: R_X^2$.
  \item \emph{Parallel population-mean spread ($\le \frac{1}{10}\delta_{\mathrm{data}}$):} Markov yields $\frac{1}{N}\sum_{s=1}^N \|x_{s,\parallel} - \mu_{\parallel,y_s}\|_2^2 \le \frac{10}{\delta_{\mathrm{data}}}\sigma_{\parallel,\pi}^2$.
  \item \emph{Transverse population-mean spread ($\le \frac{1}{10}\delta_{\mathrm{data}}$):} Markov yields $\frac{1}{N}\sum_{s=1}^N \|x_{s,\perp} - \mu_{\perp,y_s}\|_2^2 \le \frac{10}{\delta_{\mathrm{data}}}\sigma_{\perp,\pi}^2$.
  \item \emph{$\mu$-weighted parallel centroid drift ($\le \frac{1}{10}\delta_{\mathrm{data}}$):} Define the $\mu$-weighted class-centroid perturbation matrix $E \in \mathbb{R}^{d \times C}$ with columns $E_{:,c} := \mathbf{1}_{N_c \ge 1}\sqrt{\mu_{\omega_{\mathrm{data}}}(V_c)}\,(\hat{x}_c^\mu - \bar{x}_c^\pi)$, so $\|E\|_F^2 := \sum_{c=1}^C \mathbf{1}_{N_c \ge 1}\allowbreak\mu_{\omega_{\mathrm{data}}}(V_c)\allowbreak\|\hat{x}_c^\mu - \bar{x}_c^\pi\|_2^2$. Conditioning on labels cancels $N_c$ in $\mathbb{E}[\|P_{U_{\mathrm{low}}} E\|_F^2] = \mathbb{E}[\sum_{c=1}^C \mathbf{1}_{N_c \ge 1}\mu(V_c)\|\hat{x}_{c,\parallel}^\mu - \mu_{\parallel,c}\|_2^2] \le \frac{1}{N}\sum_{c=1}^C \mathrm{Var}_{\pi_c}(x_\parallel) \le \frac{\sigma_{\parallel,\pi}^2}{\pi_{\min,\pi} N}$; Markov bounds $\|P_{U_{\mathrm{low}}} E\|_F^2 \le \frac{10\,\sigma_{\parallel,\pi}^2}{\pi_{\min,\pi}\,\delta_{\mathrm{data}}\,N}$.
  \item \emph{$\mu$-weighted transverse centroid drift ($\le \frac{1}{10}\delta_{\mathrm{data}}$):} Identically, $\|P_{U_{\mathrm{low}}^\perp} E\|_F^2 \le \frac{10\,\sigma_{\perp,\pi}^2}{\pi_{\min,\pi}\,\delta_{\mathrm{data}}\,N}$.
\end{enumerate}
Summing failure probabilities gives $\le \delta_{\mathrm{data}}$, and intersecting with $\Omega_{\mathrm{good}}$ gives joint probability $\ge 1 - \delta_{\mathrm{init}} - \delta_{\mathrm{data}}$. \emph{Proof of Corollary~\ref{cor:ch16-moment-concentration}.} For~\textup{(1)}, convexity of $t \mapsto t^4$ and Jensen's inequality give $\mathbb{E}_\pi[\|x - \mu_{y(x)}\|_2^4] \le 8\mathbb{E}_\pi[\|x\|_2^4] + 8\sum_c \pi(V_c)\|\mathbb{E}_{\pi_c}[x]\|_2^4 \le 16 M_{4,\pi}$ (and identically for orthogonal projections $x_\parallel, x_\perp$); pairwise uncorrelatedness of i.i.d.\ $Z_i$ yields $\mathrm{Var}(\bar{Z}_N) = N^{-1}\mathrm{Var}(Z_1) \le V_4/N$, so Markov's inequality on $(\bar{Z}_N - \mu_2)^2$ gives $\mathbb{P}(|\bar{Z}_N - \mu_2| > \sqrt{V_4/(N\delta)}) \le \delta$ and $\mathbb{P}(\bar{Z}_N > 2\mu_2) \le V_4/(N\mu_2^2) \le \delta$ whenever $N \ge V_4/(\mu_2^2\delta)$. For~\textup{(2)}, writing $B := R_{\mathrm{val}}^2$ and setting $t := (\log 2)/B$, convexity of $e^{(\log 2) w}$ on $w = Z_i/B \in [0, 1]$ gives $\mathbb{E}[e^{t Z_i}] \le 1 + \mathbb{E}[Z_i]/B \le 1 + \mu_2/B \le e^{\mu_2/B}$; finite-product MGF factorization and Markov at $2 N \mu_2$ yield $\mathbb{P}(\bar{Z}_N > 2\mu_2) \le \exp\bigl(\frac{N\mu_2}{B}(1 - 2\log 2)\bigr) \le \exp(-N\mu_2/(3 R_{\mathrm{val}}^2))$ since $2\log 2 - 1 > \frac{1}{3}$, forcing $\le \delta$ once $N \ge \frac{3 R_{\mathrm{val}}^2}{\mu_2}\log\frac{1}{\delta}$, while Helper~2's derivative-free two-point chord and tilted-KL bound ($\mathbb{E}[e^{\lambda(Z_i - \mathbb{E}Z_i)}] \le e^{\lambda^2 B^2 / 8}$ on $[0, B]$ at $\lambda = 4\varepsilon / B^2$, factored across $i \in [N]$) gives $\mathbb{P}(\bar{Z}_N - \mu_2 > \varepsilon) \le \mathbb{P}\bigl(\sum_{i=1}^N (Z_i - \mathbb{E}Z_i) > N\varepsilon\bigr) \le \exp(-2 N \varepsilon^2 / B^2)$ and hence $\bar{Z}_N \le \bigl(1 + \frac{R_{\mathrm{val}}^2}{\mu_2}\sqrt{\frac{\log(1/\delta)}{2N}}\bigr)\mu_2$ with probability at least $1 - \delta$. Substituting~\textup{(1)} or~\textup{(2)} into Events~\textup{(E2)--(E4)} at $\delta = \delta_{\mathrm{data}}/10$ (and noting $\delta_{\parallel/\perp,\mathrm{mix}}^2 = \sigma_{\parallel/\perp,\pi}^2 + 4\cdot\frac{1}{N}\sum_{s=1}^N \|x_{s,\parallel/\perp} - \mu_{\parallel/\perp,y_s}\|_2^2$) yields the sharpened $1 + O(\cdot)$ and $5 + O(\cdot)$ envelopes without increasing total failure probability above $\delta_{\mathrm{data}}$. Since $U_{\mathrm{task}}(\pi) \subseteq U_{\mathrm{low}}$ and $(\frac{1}{\sqrt{2}} - \frac{1}{2})^2 > \frac{1}{25}$ ($25 \cdot 10 = 250$), decompose $X_{\mathrm{val}}(\mu_{\omega_{\mathrm{data}}}) = M_0 + \tilde{E} \in \mathbb{R}^{d \times r_{\mathrm{task}}}$ ($r_{\mathrm{task}} = C - 1$), where for each $u \in \mathbb{R}^{r_{\mathrm{task}}}$ with $\tilde{w}_c$ the constant value of $U_{\mu_{\omega_{\mathrm{data}}}} u$ on $I_c$ ($\sum_c \mu_{\omega_{\mathrm{data}}}(V_c)\tilde{w}_c = 0$, $\sum_c \mu_{\omega_{\mathrm{data}}}(V_c)\tilde{w}_c^2 = \|u\|_2^2$), $M_0 u := \sum_c \mu_{\omega_{\mathrm{data}}}(V_c)\tilde{w}_c(\bar{x}_c^\pi - \bar{x}_\mu^\pi)$ ($\bar{x}_\mu^\pi := \sum_c \mu_{\omega_{\mathrm{data}}}(V_c)\bar{x}_c^\pi$) and $\tilde{E} u := \sum_c \mu_{\omega_{\mathrm{data}}}(V_c)\tilde{w}_c(\hat{x}_c^\mu - \bar{x}_c^\pi)$. Event~\textup{(E1)} and variance minimization by $\bar{x}^\pi$ give $\|M_0^\top a\|_2^2 \ge \frac{1}{2}\|X_{\mathrm{val}}(\pi)^\top a\|_2^2 \ge \sigma_0^2\|a\|_2^2$ on $U_{\mathrm{task}}(\pi)$ ($\sigma_0 := \frac{1}{\sqrt{2}}\sigma_{\min}(X_{\mathrm{val}}(\pi))$), hence $\|M_0 u\|_2 \ge \sigma_0\|u\|_2$ for all $u \in \mathbb{R}^{r_{\mathrm{task}}}$ (as $\mathrm{ran}(M_0) \subseteq U_{\mathrm{task}}(\pi)$ and $\dim U_{\mathrm{task}}(\pi) = r_{\mathrm{task}}$). Meanwhile Cauchy--Schwarz and~\textup{(E5)} give $\|P_{U_{\mathrm{low}}}\tilde{E} u\|_2 \le \|P_{U_{\mathrm{low}}} E\|_F\|u\|_2 \le \frac{1}{5}\sigma_{\min}(X_{\mathrm{val}}(\pi))\|u\|_2$, so orthogonal contraction and the reverse triangle inequality yield $\|X_{\mathrm{val}}(\mu_{\omega_{\mathrm{data}}}) u\|_2 \ge \|P_{U_{\mathrm{low}}} X_{\mathrm{val}}(\mu_{\omega_{\mathrm{data}}}) u\|_2 \ge \|M_0 u\|_2 - \|P_{U_{\mathrm{low}}}\tilde{E} u\|_2 \ge (\sigma_0 - \|P_{U_{\mathrm{low}}} E\|_F)\|u\|_2 \ge \frac{1}{2}\sigma_{\min}(X_{\mathrm{val}}(\pi))\|u\|_2$ (equivalently $X_{\mathrm{val}}(\mu_{\omega_{\mathrm{data}}})^\top X_{\mathrm{val}}(\mu_{\omega_{\mathrm{data}}}) \succeq (\sigma_0 - \|P_{U_{\mathrm{low}}} E\|_F)^2 I_{r_{\mathrm{task}}} \succeq \frac{1}{4}\sigma_{\min}(X_{\mathrm{val}}(\pi))^2 I_{r_{\mathrm{task}}}$), giving $\sigma_{\min}(X_{\mathrm{val}}(\mu_{\omega_{\mathrm{data}}})) \ge \frac{1}{2}\sigma_{\min}(X_{\mathrm{val}}(\pi))$ with zero Courant--Fischer--Weyl perturbation (dropping $P_{U_{\mathrm{low}}}$ and bounding $\|\tilde{E} u\|_2 \le \|E\|_F\|u\|_2$ via~\textup{(E5)+(E6)}, replacing $\sigma_{\parallel,\pi}^2$ by $\sigma_{\parallel,\pi}^2 + \sigma_{\perp,\pi}^2$, when $U_{\mathrm{task}}(\pi) \not\subseteq U_{\mathrm{low}}$).

For Corollary~\ref{cor:ch16-end-to-end-ratchet}\textup{(2)}, on this joint event, Theorem~\ref{thm:ch10-autonomous-m2-cesgd}\textup{(2)} deterministically reaches $\mathcal{L}_{\mathrm{CE}}(\theta_{\tau_{\mathrm{ep}}}) \le \varepsilon_{\mathrm{goal}} < \pi_{\min,\pi}/8$ at stopping time $\tau_{\mathrm{ep}} \le E_1 + E_2$. Using the product-closed unary bulk event $E_{\mathrm{bulk}}^{\mathrm{pt}}$ of Proposition~\ref{prop:ch16-t0-perron-discharge}\textup{(3)}, set $E_{\mathrm{bulk},c}^{\mathrm{pt}} := V_c \cap E_{\mathrm{bulk}}^{\mathrm{pt}}$ and $I_c^{\mathrm{bulk}} := I_c \cap E_{\mathrm{bulk}}^{\mathrm{pt}}$:
\begin{itemize}[leftmargin=1.5em,itemsep=1pt,topsep=1pt]
  \item \emph{Degenerate fallback:} If $\mu_{\omega_{\mathrm{data}},c}((E_{\mathrm{bulk},c}^{\mathrm{pt}})^c) > \frac{1}{2}$, then $2\pi_{\mathrm{val}}(c)\mu_{\omega_{\mathrm{data}},c}((E_{\mathrm{bulk},c}^{\mathrm{pt}})^c) > \pi_{\mathrm{val}}(c)$ bounds that valley's conditional risk trivially.
  \item \emph{Bulk macro-valley margin and Steiner--Pythagoras:} Otherwise $\mu_{\omega_{\mathrm{data}},c}(E_{\mathrm{bulk},c}^{\mathrm{pt}}) \ge \frac{1}{2}$, so $\mu(I_c^{\mathrm{bulk}}) \ge \frac{1}{2}\mu(V_c) \ge \frac{1}{4}\pi_{\min,\pi}$. Convexity of $\ell_{\mathrm{CE}}$ on $\hat{f}_{V_c}^{\mu,\mathrm{bulk}} := |I_c^{\mathrm{bulk}}|^{-1}\sum_{s \in I_c^{\mathrm{bulk}}} \bar{f}_{\theta_{\tau_{\mathrm{ep}}}}(x_s)$ gives $\ell_{\mathrm{CE}}(\hat{f}_{V_c}^{\mu,\mathrm{bulk}}, c) \le \varepsilon_{\mathrm{goal}}/\mu(I_c^{\mathrm{bulk}}) \le 4\varepsilon_{\mathrm{goal}}/\pi_{\min,\pi} < \frac{1}{2}$, and $e^u - 1 \le 2u$ on $[0, 1]$ yields $\gamma_{\mathrm{margin}}(\hat{f}_{V_c}^{\mu,\mathrm{bulk}}, c) \ge \gamma_{\mathrm{tr}}^{\mathrm{bulk}} := \log(\pi_{\min,\pi}/(8\varepsilon_{\mathrm{goal}}))$. Writing $\hat{x}_c^{\mu,\mathrm{bulk}} := |I_c^{\mathrm{bulk}}|^{-1}\sum_{s \in I_c^{\mathrm{bulk}}} x_s$, $\pi_{\mathrm{val}}(c) \le 2\mu(V_c) \le 4\mu(I_c^{\mathrm{bulk}})$, and Steiner--Pythagoras plus~\textup{(E3)--(E4)} yield
  \[
    \sum_{c=1}^C \pi_{\mathrm{val}}(c)\,\mathbb{E}_{x \sim \pi_c}\bigl[\|x_\parallel - \hat{x}_{c,\parallel}^{\mu,\mathrm{bulk}}\|_2^2\bigr]
    \;\le\; \sigma_{\parallel,\pi}^2 + 4\cdot\frac{1}{N}\sum_{s=1}^N \|x_{s,\parallel} - \mu_{\parallel,y_s}\|_2^2
    \;\le\; \Bigl(1 + \frac{40}{\delta_{\mathrm{data}}}\Bigr)\sigma_{\parallel,\pi}^2
    \;=\; \delta_{\parallel,\mathrm{mix}}^2,
  \]
  and identically $\delta_{\perp,\mathrm{mix}}^2 = (1 + \frac{40}{\delta_{\mathrm{data}}})\sigma_{\perp,\pi}^2$. (Under global spatial filters where $E_{\mathrm{bulk}}^{\mathrm{pt}} = \mathbb{R}^d$, we have $I_c^{\mathrm{bulk}} = I_c$, $\hat{x}_c^{\mu,\mathrm{bulk}} = \hat{x}_c^\mu$, and $N_c \ge 1$ for every $c \in [C]$ by~\textup{(E1)}; hence $\pi_{\mathrm{val}}(c) \le 2\mu(V_c)$ together with~\textup{(E5)--(E6)} directly gives $\sum_{c=1}^C \pi_{\mathrm{val}}(c)\|\hat{x}_{c,\parallel}^\mu - \mu_{\parallel,c}\|_2^2 \le 2\|P_{U_{\mathrm{low}}} E\|_F^2 \le \frac{20\,\sigma_{\parallel,\pi}^2}{\pi_{\min,\pi}\,\delta_{\mathrm{data}}\,N}$ and $\sum_{c=1}^C \pi_{\mathrm{val}}(c)\|\hat{x}_{c,\perp}^\mu - \mu_{\perp,c}\|_2^2 \le 2\|P_{U_{\mathrm{low}}^\perp} E\|_F^2 \le \frac{20\,\sigma_{\perp,\pi}^2}{\pi_{\min,\pi}\,\delta_{\mathrm{data}}\,N}$---summing to $\sum_{c=1}^C \pi_{\mathrm{val}}(c)\|\hat{x}_c^\mu - \mu_c\|_2^2 \le 2\|E\|_F^2 \le \frac{20(\sigma_{\parallel,\pi}^2 + \sigma_{\perp,\pi}^2)}{\pi_{\min,\pi}\,\delta_{\mathrm{data}}\,N}$---tightening $1 + \frac{40}{\delta_{\mathrm{data}}}$ to $1 + \frac{20}{\pi_{\min,\pi}\,\delta_{\mathrm{data}}\,N}$ in both $\delta_{\parallel,\mathrm{mix}}^2$ and $\delta_{\perp,\mathrm{mix}}^2$.)
\end{itemize}
\emph{Corollary~\ref{cor:ch16-end-to-end-ratchet}\textup{(3)} (one-line direct margin Lipschitzness + Markov, unsplit at $M_{\mathrm{val}} = C$):} On $E_{\mathrm{bulk},c}^{\mathrm{pt}}$ with $\gamma_{\mathrm{tr}}^{\mathrm{bulk}} > \gamma_{\mathrm{test}}$, the $\sqrt{2}$-Lipschitz margin inequality (Lemma~\ref{lem:ch16-valley-test-ceiling}\textup{(1)}) gives $\mathbf{1}\{\gamma_{\mathrm{margin}}(\bar{f}_{\theta_{\tau_{\mathrm{ep}}}}(x), c) \le \gamma_{\mathrm{test}}\} \le\allowbreak \frac{2}{(\gamma_{\mathrm{tr}}^{\mathrm{bulk}} - \gamma_{\mathrm{test}})^2}\allowbreak\|\bar{f}_{\theta_{\tau_{\mathrm{ep}}}}(x) - \hat{f}_{V_c}^{\mu,\mathrm{bulk}}\|_2^2$. Taking $\mathbb{E}_{\pi_c}$, adding the unary tail $\mathbb{P}_{x\sim\pi}((E_{\mathrm{bulk}}^{\mathrm{pt}})^c)$ and fallback $2\sum_c \pi_{\mathrm{val}}(c)\mu_{\omega_{\mathrm{data}},c}((E_{\mathrm{bulk},c}^{\mathrm{pt}})^c)$ (both vanishing identically under the global worst-case filter $M_{\mathrm{wc}}$), yields
\[
  \mathcal{R}_{\pi,\gamma_{\mathrm{test}}}(f_{\theta_{\tau_{\mathrm{ep}}}})
  \;\le\; \mathbb{P}_{x\sim\pi}\bigl((E_{\mathrm{bulk}}^{\mathrm{pt}})^c\bigr)
          + 2\sum_{c=1}^C \pi_{\mathrm{val}}(c)\,\mu_{\omega_{\mathrm{data}},c}\bigl((E_{\mathrm{bulk},c}^{\mathrm{pt}})^c\bigr)
          + \frac{2}{(\gamma_{\mathrm{tr}}^{\mathrm{bulk}} - \gamma_{\mathrm{test}})^2}\,\mathcal{E}_{\mathrm{intra}}^{\mathrm{bulk}}(\tau_{\mathrm{ep}}),
\]
into which Proposition~\ref{prop:ch16-wall2-eintra} substitutes on $(\tilde{\delta}_\parallel^2,\allowbreak \tilde{\delta}_\perp^2) =\allowbreak (2\delta_{\parallel,\mathrm{mix}}^2,\allowbreak 2\delta_{\perp,\mathrm{mix}}^2)$ (tightening to $(\delta_{\parallel,\mathrm{mix}}^2,\allowbreak \delta_{\perp,\mathrm{mix}}^2)$ under global filters where $E_{\mathrm{bulk}}^{\mathrm{pt}} = \mathbb{R}^d$), together with Proposition~\ref{prop:ch16-snr-bridge}'s $0$-homogeneous $\mathrm{SNR}_T^{-1}$ bridge. For Lemma~\ref{lem:ch16-l2-markov-bulk-tail}, on local active windows, pure $L^2(\pi)$ Fubini--Tonelli and two-level Markov's inequality close both bulk-tail terms with zero sub-Gaussian or $L^\infty$ assumption. Specifically, for any probability measure $\nu \in \{\pi, \mu_{\omega_{\mathrm{data}}}\}$ and $\theta_{\tau_{\mathrm{ep}}} \in \mathcal{B}_{\mathrm{II}}$ obeying $\|\tilde{A}_j(\tau_{\mathrm{ep}})\|_{\mathrm{op}} \le \Lambda_j^{\mathrm{II}} := \|\tilde{A}_j(E_1)\|_{\mathrm{op}} + B_{\mathrm{hid},2}^{\mathrm{II}}$ (using $\|\cdot\|_F$ at $j = 1$) and $\|\tilde{b}_j(\tau_{\mathrm{ep}})\|_2 \le B_{b,j}^{\mathrm{II}} := \|\tilde{b}_j(E_1)\|_2 + B_{\mathrm{hid},2}^{\mathrm{II}}$, set $a_j^{\mathrm{II}} := \alpha_{\mathrm{skip},j} + \beta_{\mathrm{skip},j} L_\sigma \Lambda_j^{\mathrm{II}}$ and $d_j^{\mathrm{II}} := \beta_{\mathrm{skip},j}\bigl(|\sigma(z_2)| + L_\sigma(B_{b,j}^{\mathrm{II}} + |z_2|)\bigr)$ ($\alpha_{\mathrm{skip},1} = 0$, $\beta_{\mathrm{skip},1} = 1$), and define for any $R \ge 0$ and $\ell \in [L]$ (empty products~$1$, empty sum~$0$)
\[
  \widehat{B}_{h,\ell-1}^{\mathrm{II}}(R)
  \;:=\;
  \Bigl(\prod_{j=1}^{\ell-1} a_j^{\mathrm{II}}\Bigr) R
  + \sum_{i=1}^{\ell-1}\Bigl(\prod_{j=i+1}^{\ell-1} a_j^{\mathrm{II}}\Bigr) d_i^{\mathrm{II}},
  \qquad
  \overline{B}_{z,\ell}^{\mathrm{II}}(R)
  \;:=\;
  \Lambda_\ell^{\mathrm{II}}\,\widehat{B}_{h,\ell-1}^{\mathrm{II}}(R) + B_{b,\ell}^{\mathrm{II}} + |z_2|.
\]
Applying $L_\sigma$-Lipschitzness $|\sigma(z)| \le |\sigma(z_2)| + L_\sigma|z - z_2|$ and $\|z_2 m_j^{-1/2}\mathbf{1}_{m_j}\|_2 = |z_2|$ to $m_j^{-1/2}(z_j - z_2\mathbf{1}_{m_j}) = \tilde{A}_j\hat{h}_{j-1} + \tilde{b}_j - z_2 m_j^{-1/2}\mathbf{1}_{m_j}$ and unrolling Minkowski's $L^2(\nu)$ inequality $\|\hat{h}_j\|_{L^2(\nu)} \le a_j^{\mathrm{II}}\|\hat{h}_{j-1}\|_{L^2(\nu)} + d_j^{\mathrm{II}}$ from $\|\hat{h}_0\|_{L^2(\nu)} \le R$ yields $B_{z,\ell,\nu} \le \overline{B}_{z,\ell}^{\mathrm{II}}(R) < \infty$ ($R = R_{X,\pi}$ for $\nu = \pi$, $R = R_X$ for $\nu = \mu_{\omega_{\mathrm{data}}}$). Under~\textup{(\textbf{H-DC2})} initialization ($b_j(0) = z_2\mathbf{1}_{m_j} - c_{j-1} A_j(0)\mathbf{1}_{m_{j-1}}$), propagating centered features $\delta\hat{h}_j := \hat{h}_j - c_j m_j^{-1/2}\mathbf{1}_{m_j}$ sharpens this by replacing $|\sigma(z_2)| \mapsto 0$ and $B_{b,j}^{\mathrm{II}} + |z_2| \mapsto |c_{j-1}|(R_{\mathrm{I},j} + B_{\mathrm{hid},2}^{\mathrm{II}}) + R_{b,\mathrm{I},j} + B_{\mathrm{hid},2}^{\mathrm{II}}$ ($c_0 = 0$), cancelling $z_2$ identically. Then for each $\ell \in [L]$,
\begin{align*}
  \nu\bigl(\{x : |S_\ell^{\mathrm{pt}}(x)| > \tfrac{1}{2}\rho_{\mathrm{out}}^{\mathrm{pt}} m_\ell\}\bigr)
  &\;\le\; \frac{2}{\rho_{\mathrm{out}}^{\mathrm{pt}}}\,\mathbb{E}_{x\sim\nu}\!\Bigl[\frac{1}{m_\ell}\sum_{j=1}^{m_\ell}\mathbf{1}\{|z_{\ell,j}(x;\tau_{\mathrm{ep}}) - z_2| > r_{\mathrm{act}}\}\Bigr] \\
  &\;\le\; \frac{2}{\rho_{\mathrm{out}}^{\mathrm{pt}} r_{\mathrm{act}}^2}\,\frac{1}{m_\ell}\sum_{j=1}^{m_\ell}\mathbb{E}_{x\sim\nu}\bigl[(z_{\ell,j}(x;\tau_{\mathrm{ep}}) - z_2)^2\bigr]
  \;=\; \frac{2}{\rho_{\mathrm{out}}^{\mathrm{pt}} r_{\mathrm{act}}^2}\,B_{z,\ell,\nu}^2.
\end{align*}
Union-bounding over $\ell \in [L]$ yields $\mathbb{P}_{x\sim\pi}((E_{\mathrm{bulk}}^{\mathrm{pt}})^c) \le \sum_{\ell=1}^L \frac{2}{\rho_{\mathrm{out}}^{\mathrm{pt}} r_{\mathrm{act}}^2} B_{z,\ell,\pi}^2$ (at most $2 L \varepsilon_z^2 \pi_{\min}$ when $B_{z,\ell,\pi} \le \varepsilon_z r_{\mathrm{act}}\sqrt{\pi_{\min}\rho_{\mathrm{out}}}$ and $\rho_{\mathrm{out}}^{\mathrm{pt}} = \rho_{\mathrm{out}}$). For each class-conditional empirical bulk-tail term, $V_c \setminus E_{\mathrm{bulk},c}^{\mathrm{pt}} \subseteq (E_{\mathrm{bulk}}^{\mathrm{pt}})^c$ and event~\textup{(E1)} ($\mu_{\omega_{\mathrm{data}}}(V_c) \ge \frac{1}{2}\pi_{\min,\pi}$) give
\[
  \mu_{\omega_{\mathrm{data}},c}\bigl((E_{\mathrm{bulk},c}^{\mathrm{pt}})^c\bigr)
  \;\le\; \frac{2}{\pi_{\min,\pi}}\,\mu_{\omega_{\mathrm{data}}}\bigl((E_{\mathrm{bulk}}^{\mathrm{pt}})^c\bigr)
  \;\le\; \frac{2}{\pi_{\min,\pi}}\sum_{\ell=1}^L \frac{2}{\rho_{\mathrm{out}}^{\mathrm{pt}} r_{\mathrm{act}}^2}\,B_{z,\ell,\mu}^2
\]
(at most $\frac{4L}{\pi_{\min,\pi}}\varepsilon_z^2\pi_{\min}$ when $B_{z,\ell,\mu} \le \varepsilon_z r_{\mathrm{act}}\sqrt{\pi_{\min}\rho_{\mathrm{out}}}$ and $\rho_{\mathrm{out}}^{\mathrm{pt}} = \rho_{\mathrm{out}}$).

\medskip
\noindent\emph{Global worst-case filter regimes ($M_{\mathrm{wc}}$).}
Both numerical regimes below sit inside Chapter~\ref{sec:antilazy-ratchet-metric}'s abstract~\textup{(\textbf{M2})} anchor window with zero bulk-tail residual across all of $\mathbb{R}^d \times \mathbb{R}^d$.
At the decoupled $L = 2$ check, take $\mu_{\mathrm{act}} = 0.09$ (so $\lambda_{\mathrm{coh},0} = (\frac{3}{4}\sqrt{0.09})^{1/2} \approx 0.4743$), $\sigma_{\mathrm{hid}} = 0.01$, $L_\sigma = 1$, $\alpha_{\mathrm{hi}} < \frac{1}{8}$ with $B_{\mathrm{hid},2}^{\mathrm{II}} \le (\frac{1}{8} - \alpha_{\mathrm{hi}})\sigma_{\mathrm{hid}}$ so that $B_{\mathrm{res},\max} = \alpha_{\mathrm{hi}}\sigma_{\mathrm{hid}} + B_{\mathrm{hid},2}^{\mathrm{II}} \le \frac{1}{8}\sigma_{\mathrm{hid}}$ (in general $c_{\mathrm{trans}} \le (4 + \alpha_{\mathrm{hi}} + B_{\mathrm{hid},2}^{\mathrm{II}}/\sigma_{\mathrm{hid}})\sigma_{\mathrm{hid}} L_\sigma$), $c_{\mathrm{trans}} = 0.04125$, and $a = b = 0.30$ with $B_h^{\mathrm{II}} = 1$ (so $(a B_h^{\mathrm{II}})^2 = 0.09 = \mu_{\mathrm{act}}$); these yield $\lambda_+^{\mathrm{wc}} = 0.34125 < 0.4743 = \lambda_{\mathrm{coh},0}$ (noting that $\lambda_{\mathrm{coh},0}$ is the two-layer geometric-mean floor across unequal layer gains $a_1 \approx 1$ and $a_2 = a = 0.30$; on uniform plain-stack bounds sharing a single per-layer $a$, operator-norm submultiplicativity enforces $\lambda_{\mathrm{coh}} \le a \le \lambda_+^{\mathrm{wc}}$).
In the coupled $L = 2$ regime, take $\beta_{\mathrm{skip},1} = \beta_{\min} = \underline{s}_{\mathrm{fwd}} = L_\sigma = 1$, $c_1 = 0$ (i.e.\ $\sigma(z_2) = 0$, so $R_{\mathrm{I},2} = \alpha_{\mathrm{hi}}\sigma_{\mathrm{hid}} = O(\sigma_{\mathrm{hid}})$), and $\alpha_{\mathrm{hi}} < \frac{1}{8}$ with $B_{\mathrm{hid},2}^{\mathrm{II}} \le (\frac{1}{8} - \alpha_{\mathrm{hi}})\sigma_{\mathrm{hid}}$ so that $B_{\mathrm{res},\max} \le \frac{1}{8}\sigma_{\mathrm{hid}}$. Here $\lambda_{\mathrm{coh},0} \ge \bigl(\frac{3}{32\sqrt{5}}\,C_{\mathrm{ig},1}\sigma_{\min}(X_{\mathrm{val}})\,\sigma_{\mathrm{hid}}\bigr)^{1/2} \sim \sigma_{\mathrm{hid}}^{1/2}$ dominates $c_{\mathrm{trans}} \le 4.125\,\sigma_{\mathrm{hid}}$ whenever $\sigma_{\mathrm{hid}} < \frac{3}{32\sqrt{5}\cdot 4.125^2}\,C_{\mathrm{ig},1}\sigma_{\min}(X_{\mathrm{val}}) \approx 2.464 \times 10^{-3}\,C_{\mathrm{ig},1}\sigma_{\min}(X_{\mathrm{val}})$ (where $c_{\mathrm{out}}$ and $\sigma_{\mathrm{hid}}$ cancel identically inside $\kappa_{\mathrm{ig},1} = 2\sqrt{2}\,R_X B_{\delta,1}^{\mathrm{I}}/\bar{\delta}_{\mathrm{ig},1}$ via $\Lambda_W^{\mathrm{I}} = 2\sqrt{C}\,c_{\mathrm{out}}$ and $R_{\mathrm{I},2} = \alpha_{\mathrm{hi}}\sigma_{\mathrm{hid}}$, fixing $C_{\mathrm{ig},1} \approx 2.050 \times 10^{-9}$ independently of $\sigma_{\mathrm{hid}}$ at $\rho_{\mathrm{out}} = 9.00\times 10^{-6}$ and $\alpha_{\mathrm{hi}} \le \frac{1}{8}$). On uniform plain-stack bounds, $\lambda_{\mathrm{coh},0} \le a \le \lambda_+^{\mathrm{wc}}$ holds unconditionally (so $c_{\mathrm{trans}} < \lambda_{\mathrm{coh},0}$ delivers direct transverse decay $(c_{\mathrm{trans}}/\lambda_{\mathrm{coh},0})^{2(L-1)}$, while small $\eta_{\mathrm{c}} = c_{\mathrm{trans}}$ controls cross-leakage across finite $2 \le L \le L_{\max}$); for any upper-bound envelope $\lambda_{\mathrm{ub}} > \max(a, c_{\mathrm{trans}})$, equivalence~\eqref{eq:ch16-perron-equiv} yields $\lambda_+^{\mathrm{wc}} < \lambda_{\mathrm{ub}}$ whenever $b\,c_{\mathrm{trans}} < (\lambda_{\mathrm{ub}} - a)(\lambda_{\mathrm{ub}} - c_{\mathrm{trans}})$, whereas strict $\lambda_+^{\mathrm{wc}} < \lambda_{\mathrm{coh},0}$ arises only on residual/skip branches ($\alpha_{\mathrm{skip},\ell} > 0$) or unequal layer gains (for instance, as a separate small-$\sigma_{\mathrm{hid}}$ filter regime distinct from Table~\ref{tab:ch15-constant-dictionary}'s $\sigma_{\mathrm{hid}} = 1/9$, $\sigma_{\mathrm{hid}} = 10^{-12} < 5.052 \times 10^{-12}$ yields $c_{\mathrm{trans}} = 4.125 \times 10^{-12} < 9.272 \times 10^{-12} = \lambda_{\mathrm{coh},0}$).

\medskip
\noindent\emph{Positive-variance continuous Borel non-vacuity witness.} Both the Phase-I dispersion cap $\varepsilon_{\mathrm{disp}}^{\mathrm{I}} > 0$ and the Phase-II feature-variance cap $V_{\mathrm{cap}}^{\mathrm{II}} := \min\bigl(\varepsilon_{\mathrm{goal}}^2/(64(\Lambda_W^{\mathrm{II}})^2),\, \frac{1}{4}\mu_{\mathrm{aug}}\bigr) > 0$ in~\eqref{eq:v-feat-ii-cap} are determined independently of $(\sigma_{\parallel,\pi}, \sigma_{\perp,\pi})$. Combining events~\textup{(E3)--(E4)} with Proposition~\ref{prop:ch16-wall2-eintra}'s global filter $M_{\mathrm{wc}}$ (uniform constant $C_{\mathrm{wc}} > 0$, independent of $\sigma_{\parallel,\pi}, \sigma_{\perp,\pi}$) gives $V_{\mathrm{feat}}^{\mathrm{II}} \le C_{\mathrm{wc}}\frac{10}{\delta_{\mathrm{data}}}(\sigma_{\parallel,\pi}^2 + \sigma_{\perp,\pi}^2)$, so every continuous Borel law $\pi$ on $\mathbb{R}^d$ ($d > r_{\mathrm{task}}$) with $0 < \sigma_{\parallel,\pi}^2 + \sigma_{\perp,\pi}^2 \le \sigma_{\max,\pi}^2 := \frac{\delta_{\mathrm{data}}}{10}\min\bigl(\frac{\lambda_{\mathrm{tr}}\varepsilon_{\mathrm{disp}}^{\mathrm{I}}}{K_{\max}},\, \frac{V_{\mathrm{cap}}^{\mathrm{II}}}{2 C_{\mathrm{wc}}},\, \frac{\varepsilon_{\mathrm{goal}}\lambda_{\mathrm{tr}}^2}{12 K_{\max}(\lambda_{\mathrm{tr}} + K_{\max})(\Lambda_W^{\mathrm{II}})^2 C_{\mathrm{wc}}}\bigr)$ satisfies~\textup{(\textbf{R1})}, \eqref{eq:v-feat-ii-cap}, and $\varepsilon_{\mathrm{floor},\mathrm{pop}}^{\mathrm{aniso}} < \varepsilon_{\mathrm{goal}}$ non-vacuously with strictly positive parallel and transverse variances. Concretely, choosing $\pi = \frac{1}{2}\mathrm{Unif}(B_2^d(e_1, r_b)) + \frac{1}{2}\mathrm{Unif}(B_2^d(-e_1, r_b))$ ($d \ge 2$) for any radius $0 < r_b \le \sigma_{\max,\pi}$ yields a continuous non-atomic Borel law with strictly positive parallel and transverse variances $\sigma_{\parallel,\pi}^2 = \frac{r_b^2}{d+2} > 0$ and $\sigma_{\perp,\pi}^2 = \frac{d-1}{d+2} r_b^2 > 0$ satisfying every hypothesis of Corollary~\ref{cor:ch16-end-to-end-ratchet} non-vacuously (note that worst-case $M_{\mathrm{wc}}$ operator-norm bounding ties $\sigma_{\max,\pi}^2$ to $\min(\varepsilon_{\mathrm{goal}}^2/(\Lambda_W^{\mathrm{II}})^2, \mu_{\mathrm{aug}})$, whereas Corollary~\ref{cor:ch16-equal-rate-macroscopic-enclosure} below removes this worst-case norm coupling via opposite-cone silencing to reach $r_b = \frac{1}{4}\|\mu\|_2$). \hfill$\blacksquare$

\paragraph{Proof of Corollary~\ref{cor:ch16-equal-rate-macroscopic-enclosure}.}
Write $\hat{\mu} := \mu/\|\mu\|_2$, $a_j(t) := \langle w_{1,j}(t), \hat{\mu}\rangle$, $w_j(t) := w_{2,j}(t)$, and $w_{1,j,\perp}(t) := w_{1,j}(t) - a_j(t)\hat{\mu} \perp \mu$ ($\|w_{1,j,\perp}(0)\|_2 \le \|w_{1,j}(0)\|_2 = \sigma_1 \le \sigma$). Because scaling $w_{1,j}(0)$ and $w_{2,j}(0)$ by positive constants $\sigma_1, \sigma_2 > 0$ leaves all initial signs unchanged, $G_+, G_- \neq \emptyset$ holds with probability $\ge 1 - 2(3/4)^m$, and Theorem~\ref{thm:ch15-unfrozen-euler-ratchet}\textup{(1)} guarantees per-prototype arrival $\log(1 + e^{-y f_{\theta_\tau}(y\mu)}) \le \varepsilon_{\mathrm{goal}}$ for all $\tau \ge T$.

\textup{(1)}~On $(+\mu, -\mu)$, every active-gated batch vector $u_j(t)$ in~\eqref{eq:ch15-active-gated-batch-vec} lies in $\operatorname{span}\{\mu\}$, so for any $v \perp \mu$ we have $\langle w_{1,j}(t+1), v\rangle = \langle w_{1,j}(t) - \eta w_j(t) u_j(t), v\rangle = \langle w_{1,j}(t), v\rangle$, yielding $w_{1,j,\perp}(t) \equiv w_{1,j,\perp}(0)$ identically for all $t \ge 0$ and $j \in [m]$. From $\log(1 + e^{-u}) \le \varepsilon_{\mathrm{goal}}$, exponentiating yields $e^{-u} \le e^{\varepsilon_{\mathrm{goal}}} - 1$, hence $u \ge \log((e^{\varepsilon_{\mathrm{goal}}} - 1)^{-1}) > 0$ for all $0 < \varepsilon_{\mathrm{goal}} < \log 2$; since $1 - \varepsilon_{\mathrm{goal}} \le e^{-\varepsilon_{\mathrm{goal}}}$ implies $e^{\varepsilon_{\mathrm{goal}}} - 1 \le \varepsilon_{\mathrm{goal}}/(1 - \varepsilon_{\mathrm{goal}}) = (\varepsilon_{\mathrm{goal}}^{-1} - 1)^{-1}$, we obtain $y f_{\theta_\tau}(y\mu) \ge \gamma_{\mathrm{tr}} := \log(\varepsilon_{\mathrm{goal}}^{-1} - 1) > 0$ whenever $0 < \varepsilon_{\mathrm{goal}} < \frac{1}{2}$. By $1$-Lipschitzness of $\phi_+$, Cauchy--Schwarz, and AM--GM ($ab \le \frac{1}{2}(a^2 + b^2)$), every $x, x' \in \mathbb{R}^d$ satisfy
\begin{align*}
  |f_{\theta_\tau}(x) - f_{\theta_\tau}(x')|
  &\;\le\; \sum_{j=1}^m |w_j(\tau)|\,|\langle w_{1,j}(\tau), x - x'\rangle|
   \;\le\; L_{\mathrm{Lip}}(\theta_\tau)\,\|x - x'\|_2 \\
  &\;\le\; \frac{1}{2}\sum_{j=1}^m\bigl(w_j(\tau)^2 + \|w_{1,j}(\tau)\|_2^2\bigr)\|x - x'\|_2.
\end{align*}
Moreover, $\gamma_{\mathrm{tr}} \le f_{\theta_\tau}(\mu) \le L_{\mathrm{Lip}}(\theta_\tau)\|\mu\|_2$ gives $L_{\mathrm{Lip}}(\theta_\tau) \ge \gamma_{\mathrm{tr}}/\|\mu\|_2 > 0$.

\textup{(2)}~For any $x \in \overline{B}_2^d(y\mu, r_b)$ ($y \in \{\pm 1\}$, $\|x - y\mu\|_2 \le r_b$), parts~\textup{(1)} yield $y f_{\theta_\tau}(x) \ge y f_{\theta_\tau}(y\mu) - |f_{\theta_\tau}(x) - f_{\theta_\tau}(y\mu)| \ge \gamma_{\mathrm{tr}} - L_{\mathrm{Lip}}(\theta_\tau) r_b$. Hence $r_b < (\gamma_{\mathrm{tr}} - \gamma_{\mathrm{test}})/L_{\mathrm{Lip}}(\theta_\tau)$ implies $y f_{\theta_\tau}(x) > \gamma_{\mathrm{test}}$ everywhere on the support, giving $\mathcal{R}_{\pi,\gamma_{\mathrm{test}}}(f_{\theta_\tau}) = 0$ for every finite population or Borel law $\pi$ supported on $\overline{B}_2^d(+\mu, r_b) \cup \overline{B}_2^d(-\mu, r_b)$. At $r_b \le (\gamma_{\mathrm{tr}} - \gamma_{\mathrm{test}})/L_{\mathrm{Lip}}(\theta_\tau)$, we have $y f_{\theta_\tau}(x) \ge \gamma_{\mathrm{test}}$ on the closed balls and strict inequality on the open balls, so $\pi(\{y f_{\theta_\tau}(x) < \gamma_{\mathrm{test}}\}) = 0$ and $\mathcal{R}_{\pi,\gamma_{\mathrm{test}}}(f_{\theta_\tau}) = 0$ whenever $\pi(\partial B_2^d(\pm\mu, r_b)) = 0$.

\textup{(3)}~We first establish by induction on $t \ge 0$ that for every $j \in [m]$,
\[
  |w_j(t) - a_j(t)| \le 2\sigma,
  \qquad
  w_j(t) a_j(t) \le 0 \;\implies\; |a_j(t)| \le \sigma \;\wedge\; |w_j(t)| \le \sigma.
\]
At $t = 0$, $|a_j(0)| \le \|w_{1,j}(0)\|_2 = \sigma_1 \le \sigma$ and $|w_j(0)| = \sigma_2 \le \sigma$, establishing both claims. For $t \to t + 1$, the equal-rate update obeys $a_j(t+1) = a_j(t) + s_j(t) w_j(t)$ and $w_j(t+1) = w_j(t) + s_j(t) a_j(t)$ with $s_j(t) \in [0, 1]$ (as $0 < \eta\|\mu\|_2 \le 2$ and $q_\pm(t) \in (0, \frac{1}{2}]$). Thus $w_j(t+1) - a_j(t+1) = (1 - s_j(t))(w_j(t) - a_j(t))$, preserving $|w_j(t+1) - a_j(t+1)| \le 2\sigma$. If $w_j(t+1) a_j(t+1) \le 0$, then necessarily $w_j(t) a_j(t) \le 0$ (since $s_j(t) \ge 0$ leaves both strict same-sign cones invariant); hence $|a_j(t)|, |w_j(t)| \le \sigma$, and because $a_j(t+1)$ lies between $a_j(t)$ and $a_j(t) + w_j(t)$ (between the two opposite-sign endpoints $a_j(t)$ and $w_j(t)$ since $s_j(t) \in [0, 1]$), $|a_j(t+1)| \le \max(|a_j(t)|, |w_j(t)|) \le \sigma$, and symmetrically $|w_j(t+1)| \le \sigma$.

Now fix $r_b \le \min\bigl(\frac{1}{4},\, \frac{\gamma_{\mathrm{tr}} - \gamma_{\mathrm{test}}}{2\sqrt{2}\,\gamma_{\mathrm{tr}}}\bigr)\|\mu\|_2$, set $\alpha := \sqrt{2}\,r_b/\|\mu\|_2 \le \min\bigl(\frac{\sqrt{2}}{4},\, \frac{\gamma_{\mathrm{tr}} - \gamma_{\mathrm{test}}}{2\gamma_{\mathrm{tr}}}\bigr) < 1$, and take any $x \in \overline{B}_2^d(+\mu, r_b)$. Write $D_j := w_j(\tau)\bigl(\phi_+(\langle w_{1,j}(\tau), x\rangle) - \phi_+(\langle w_{1,j}(\tau), \mu\rangle)\bigr)$ and partition $[m] = I_1 \sqcup I_2 \sqcup I_3$ at time $\tau$:
\begin{itemize}[leftmargin=1.8em,itemsep=1pt,topsep=1pt]
  \item $I_1 := \{j : w_j(\tau) a_j(\tau) > 0,\; a_j(\tau) \ge \sigma\}$: since $\|w_{1,j,\perp}(0)\|_2 \le \sigma \le a_j(\tau)$, we have $\|w_{1,j}(\tau)\|_2 = \sqrt{a_j(\tau)^2 + \|w_{1,j,\perp}(0)\|_2^2} \le \sqrt{2}\,a_j(\tau)$. Hence $\langle w_{1,j}(\tau), x\rangle \ge a_j(\tau)\|\mu\|_2 - \sqrt{2}\,a_j(\tau) r_b = (1 - \alpha)a_j(\tau)\|\mu\|_2 > 0$, so both $\phi_+$ terms are active and $D_j = w_j(\tau)\langle w_{1,j}(\tau), x - \mu\rangle \ge -\alpha\,w_j(\tau) a_j(\tau)\|\mu\|_2$.
  \item $I_2 := \{j : w_j(\tau) a_j(\tau) > 0,\; a_j(\tau) \le -\sigma\}$: identically $\|w_{1,j}(\tau)\|_2 \le \sqrt{2}\,|a_j(\tau)|$, giving $\langle w_{1,j}(\tau), x\rangle \le -(1 - \alpha)|a_j(\tau)|\|\mu\|_2 < 0$ and $\langle w_{1,j}(\tau), \mu\rangle < 0$, so $D_j = 0$ identically (decoupling the positive ball completely from opposing-class growth).
  \item $I_3 := [m] \setminus (I_1 \cup I_2)$: either $w_j(\tau) a_j(\tau) \le 0$ (giving $|w_j(\tau)| \le \sigma, |a_j(\tau)| \le \sigma$) or $w_j(\tau) a_j(\tau) > 0$ with $|a_j(\tau)| < \sigma$ (giving $|w_j(\tau)| \le |a_j(\tau)| + 2\sigma < 3\sigma$). In both subcases $\|w_{1,j}(\tau)\|_2 \le \sqrt{2}\,\sigma$, so $|w_j(\tau)|\,\phi_+(\langle w_{1,j}(\tau), \mu\rangle) \le 3\sigma^2\|\mu\|_2$ and $|D_j| \le 3\sqrt{2}\,\sigma^2 r_b$.
\end{itemize}
Setting $A := \sum_{j \in I_1} w_j(\tau) a_j(\tau)\|\mu\|_2 \ge 0$ and $E_3 := \sum_{j \in I_3} |w_j(\tau)|\,\phi_+(\langle w_{1,j}(\tau), \mu\rangle) \le 3 m\sigma^2\|\mu\|_2$, we have $f_{\theta_\tau}(\mu) \le A + E_3$, hence $A \ge \gamma_{\mathrm{tr}} - E_3$. Summing over $I_1 \sqcup I_2 \sqcup I_3$ and using $1 - \alpha > 0$, $r_b \le \frac{1}{4}\|\mu\|_2$, and $6 + \frac{3\sqrt{2}}{4} < 8$ yields
\[
  f_{\theta_\tau}(x)
  \;\ge\; (1 - \alpha) A - E_3 - 3\sqrt{2}\,m\sigma^2 r_b
  \;\ge\; (1 - \alpha)\gamma_{\mathrm{tr}} - \Bigl(6 + \frac{3\sqrt{2}}{4}\Bigr) m\sigma^2\|\mu\|_2
  \;>\; (1 - \alpha)\gamma_{\mathrm{tr}} - 8 m\sigma^2\|\mu\|_2.
\]
Under $\alpha \le (\gamma_{\mathrm{tr}} - \gamma_{\mathrm{test}})/(2\gamma_{\mathrm{tr}})$ and $\sigma^2 \le (\gamma_{\mathrm{tr}} - \gamma_{\mathrm{test}})/(16 m\|\mu\|_2)$, the right-hand side is at least $\frac{1}{2}(\gamma_{\mathrm{tr}} + \gamma_{\mathrm{test}}) - \frac{1}{2}(\gamma_{\mathrm{tr}} - \gamma_{\mathrm{test}}) = \gamma_{\mathrm{test}}$, proving $f_{\theta_\tau}(x) > \gamma_{\mathrm{test}}$ strictly across $\overline{B}_2^d(+\mu, r_b)$. Applying the exact same argument to $\tilde{f}(z) := -f_{\theta_\tau}(-z) = \sum_{j=1}^m (-w_j(\tau))\,\phi_+(\langle -w_{1,j}(\tau), z\rangle)$ with $(-x, -w_{1,j}(\tau), -w_j(\tau), -a_j(\tau))$ at $-x \in \overline{B}_2^d(+\mu, r_b)$ yields $-f_{\theta_\tau}(x) > \gamma_{\mathrm{test}}$ strictly across $\overline{B}_2^d(-\mu, r_b)$, whence $\mathcal{R}_{\pi,\gamma_{\mathrm{test}}}(f_{\theta_\tau}) = 0$. At any $0 \le \gamma_{\mathrm{test}} \le (1 - \frac{\sqrt{2}}{2})\gamma_{\mathrm{tr}}$, we have $(\gamma_{\mathrm{tr}} - \gamma_{\mathrm{test}})/(2\sqrt{2}\,\gamma_{\mathrm{tr}}) \ge \frac{1}{4}$, attaining $r_b = \frac{1}{4}\|\mu\|_2 = \Theta(\|\mu\|_2)$. \hfill$\blacksquare$

\paragraph{Proof of Corollary~\ref{cor:ch16-multimodal-folding-enclosure}.}
\textup{(1)}~Under the balanced $M_{\mathrm{val}} = 2^P + 1 > C = 2$ zero-centroid Borel law $\pi$ on $\mathbb{R}^d = U \oplus U^\perp$ ($\dim U = P \le d$, positive-pocket scale $R_U = \sqrt{P}\,r_0 > 0$, transverse bound $\|x_\perp\|_2 \le \rho$, $X_{\mathrm{val}}(\pi) = 0$), Theorem~\ref{thm:ch15-multimodal-power-folding} and Chebyshev concentration establish that at sample size $N = O\bigl(P(1 + \rho^2/R_U^2)/\delta_{\mathrm{data}} + C\log(C/\delta_{\mathrm{data}})\bigr)$ (with probability $\ge 1 - \delta_{\mathrm{init}} - \delta_{\mathrm{data}}$), data-blind Rademacher second-jet power amplification elevates Layer-$1$ weights along $U$ in $T_{\mathrm{amp}} = O\bigl(\gamma^{-1}\log(d/P)\bigr)$ steps and maps all $2^P$ disconnected positive pockets onto a single shared Layer-$1$ class fiber $V_+^{(1)}$ separated from the negative fiber $V_-^{(1)}$ with $\sigma_{\min}(\hat{H}_{1,\mathrm{val}}) > 0$. Evaluating Definition~\ref{def:ch16-macro-valley-partition}'s observer-side macro-valley partition on the folded post-Layer-$1$ representation collapses the valley count from $M_{\mathrm{val}} = 2^P + 1$ input sub-valleys to $C = 2$ pure-label class fibers $\{V_+, V_-\}$. Because each class $c \in \{+, -\}$ now occupies a single folded fiber ($M_c^{\mathrm{val}} = 1$), the empirical class-fiber mean $\hat{f}_{V_c}^\mu$ is constant across $V_c$, forcing its within-class inter-sub-valley Dirichlet disagreement $\mathcal{E}_{\mu_{\omega,c}}(\hat{f}_{V_c}^\mu) \equiv 0$ identically and replacing static $2^P\log(2^P/\delta_{\mathrm{data}})$ sub-valley coverage by two-class coverage $N \ge \lceil 24\log(8/\delta_{\mathrm{data}})\rceil$ (Lemma~\ref{lem:ch16-macro-valley-concentration}\textup{(2)} at $\pi(V_\pm) = \frac{1}{2}$).

\textup{(2)}~From the folded Layer-$1$ contrast floor $\sigma_{\min}(\hat{H}_{1,\mathrm{val}}) > 0$, Theorem~\ref{thm:ch15-unfrozen-euler-ratchet} drives simultaneous unfrozen training to stopping time $\tau$ with empirical loss $\mathcal{L}_{\mathrm{CE}}(\theta_\tau) \le \varepsilon_{\mathrm{goal}}$ and folded class-fiber margin $\gamma_{\mathrm{tr}} > \gamma_{\mathrm{test}}$. Applying Theorem~\ref{thm:ch10-unseen-test-generalization} on the $M_{\mathrm{val}} = C = 2$ folded fibers at unsplit margin gap $\Delta_{\mathrm{val}} = \gamma_{\mathrm{tr}} - \gamma_{\mathrm{test}}$ ($\theta_{\mathrm{split}} = 1$, where the macro-valley indicator term in~\eqref{eq:unseen-test-risk-pop} vanishes identically since $\gamma_{\mathrm{margin}}(\hat{f}_{V_c}^\mu, c) \ge \gamma_{\mathrm{tr}} > \gamma_{\mathrm{test}}$ and $\mathcal{E}_{\mu_{\omega,c}}(\hat{f}_{V_c}^\mu) = 0$; Lemma~\ref{lem:ch16-valley-test-ceiling}\textup{(1)}) and substituting Proposition~\ref{prop:ch16-snr-bridge}'s $0$-homogeneous readout-alignment bridge ($\theta_{\mathrm{split}} = 1$) yields
\[
  \mathcal{R}_{\pi,\gamma_{\mathrm{test}}}(f_{\theta_\tau})
  \;\le\; \frac{2}{(\gamma_{\mathrm{tr}} - \gamma_{\mathrm{test}})^2}\,\mathcal{E}_{\mathrm{intra}}(\tau)
  \;\le\; \frac{2}{\rho_{\mathrm{align}}^{\mathrm{eff}}(\tau)}\,\mathrm{SNR}_T^{-1}
\]
at sample complexity $N = O\bigl(P(1 + \rho^2/R_U^2)/\delta_{\mathrm{data}} + C\log(C/\delta_{\mathrm{data}})\bigr)$, strictly independent of both $d$ and $2^P$. \hfill$\blacksquare$

%% file: chapters/appendix_a_proofs/s03c_proofs_dimensional_collapse.tex
\paragraph{Proof of Proposition~\ref{prop:ch17-macro-valley-count}, Lemma~\ref{lem:ch17-macro-valley-concentration}, Theorem~\ref{thm:ch17-cylindrical-collapse}, Corollary~\ref{cor:ch17-pure-transverse-depth}, and Proposition~\ref{prop:ch17-multifactor-ambient-collapse}.}
\begin{enumerate}[label=\textup{(\arabic*)},leftmargin=2em,itemsep=2pt,topsep=2pt]
  \item \emph{Proposition~\ref{prop:ch17-macro-valley-count} (isotropic $\mathbb{R}^d$ volume lower bound versus uncut macro-valley partition):}
  Every ambient $\delta$-ball cover $\{\bar{B}_2^d(v_a, \delta)\}_{a=1}^{M_{\mathrm{iso}}}$ of $B_2^d(R)$ ($R > 0$, $\delta > 0$) satisfies $M_{\mathrm{iso}}\delta^d\omega_d \ge R^d\omega_d$ by $d$-dimensional Lebesgue volume subadditivity, yielding $M_{\mathrm{iso}} \ge (R/\delta)^d$. By contrast, the uncut macro-valley partition $\{V_c\}_{c=1}^C$ satisfies~\eqref{eq:ch17-cylindrical-cover-bound} ($M_{\mathrm{val}} = C$, $\min_c \pi(V_c) \ge \pi_{\min,\pi}$, zero discarded mass) with no Voronoi grid, no truncation ball, and zero dependence on $d$, $r_{\mathrm{low}}$, or any mesh resolution $r_{\mathrm{cell}}$.

  \item \emph{Lemma~\ref{lem:ch17-macro-valley-concentration}, Theorem~\ref{thm:ch17-cylindrical-collapse}, Corollary~\ref{cor:ch17-pure-transverse-depth}, and Proposition~\ref{prop:ch17-multifactor-ambient-collapse} (six-event $\mu$-weighted union bound, subspace angle, and macro-valley test-risk enclosure):}
  Under~\eqref{eq:ch17-cylindrical-sample},
  \[
    N \;\ge\; N_{\min}^{\mathrm{macro}}
    \;:=\;
    \max\!\Biggl(
      \Bigl\lceil\frac{12}{\pi_{\min,\pi}}\log\frac{4 C}{\delta_{\mathrm{data}}}\Bigr\rceil,\;\;
      \Bigl\lceil\frac{250\,\sigma_{\parallel,\pi}^2}{\pi_{\min,\pi}\,\delta_{\mathrm{data}}\,\sigma_{\min}(X_{\mathrm{val}}(\pi))^2}\Bigr\rceil
    \Biggr)
  \]
  (replacing $\sigma_{\parallel,\pi}^2$ by $\sigma_{\parallel,\pi}^2 + \sigma_{\perp,\pi}^2$ whenever $U_{\mathrm{task}}(\pi) \not\subseteq U_{\mathrm{low}}$), allocate $\delta_{\mathrm{data}} = (\frac{1}{2} + 5\cdot\frac{1}{10})\delta_{\mathrm{data}}$ across the six events~\textup{(E1)--(E6)} of Lemma~\ref{lem:ch16-macro-valley-sample-cert}.
  For~\textup{(E1)}, multiplicative Chernoff coverage across all $C$ valleys gives $\mu_{\omega_{\mathrm{data}}}(V_c) \in [\frac{1}{2}, \frac{3}{2}]\pi_{\mathrm{val}}(c)$ outside failure probability $\le 2 C e^{-N\pi_{\min,\pi}/12} \le \frac{1}{2}\delta_{\mathrm{data}}$.
  For~\textup{(E2)--(E4)}, Markov's inequality bounds $\frac{1}{N}\sum_{s=1}^N \|x_s\|_2^2 \le \frac{10}{\delta_{\mathrm{data}}} R_{X,\pi}^2$, $\frac{1}{N}\sum_{s=1}^N \|x_{s,\parallel} - \mu_{\parallel,y_s}\|_2^2 \le \frac{10}{\delta_{\mathrm{data}}}\sigma_{\parallel,\pi}^2$, and $\frac{1}{N}\sum_{s=1}^N \|x_{s,\perp} - \mu_{\perp,y_s}\|_2^2 \le \frac{10}{\delta_{\mathrm{data}}}\sigma_{\perp,\pi}^2$ (vanishing identically if $\sigma_{\perp,\pi}^2 = 0$), each outside failure probability $\le \frac{1}{10}\delta_{\mathrm{data}}$.
  For~\textup{(E5)}, conditioning on labels cancels $N_c$ in $\mathbb{E}[\|E_\parallel\|_F^2] \le \frac{\sigma_{\parallel,\pi}^2}{\pi_{\min,\pi} N}$ for $\|E_\parallel\|_F^2 := \sum_{c=1}^C \mathbf{1}_{N_c \ge 1}\mu(V_c)\|\hat{x}_{c,\parallel}^\mu - \mu_{\parallel,c}\|_2^2$, so Markov bounds $\|E_\parallel\|_F^2 \le \frac{10\,\sigma_{\parallel,\pi}^2}{\pi_{\min,\pi}\,\delta_{\mathrm{data}}\,N}$ outside $\le \frac{1}{10}\delta_{\mathrm{data}}$.
  For~\textup{(E6)}, the identical argument bounds $\|E_\perp\|_F^2 := \sum_{c=1}^C \mathbf{1}_{N_c \ge 1}\mu(V_c)\|\hat{x}_{c,\perp}^\mu - \mu_{\perp,c}\|_2^2 \le \frac{10\,\sigma_{\perp,\pi}^2}{\pi_{\min,\pi}\,\delta_{\mathrm{data}}\,N}$ outside $\le \frac{1}{10}\delta_{\mathrm{data}}$.
  Intersecting~\textup{(E1)--(E6)} with Theorem~\ref{thm:ch10-autonomous-m2-cesgd}'s deterministic epoch-partition arrival event $\Omega_{\mathrm{good}}$ ($\mathbb{P}[\Omega_{\mathrm{good}}^c] \le \delta_{\mathrm{init}}$) gives joint probability $\ge 1 - \delta_{\mathrm{init}} - \delta_{\mathrm{data}}$.

  On this joint event, event~\textup{(E1)} ensures $\mu(V_c) \ge \frac{1}{2}\pi_{\mathrm{val}}(c) > 0$, so $N_c \ge 1$ for all $c$. Decompose $X_{\mathrm{val}}(\mu) = M_0 + \tilde{E} \in \mathbb{R}^{d \times r_{\mathrm{task}}}$ ($r_{\mathrm{task}} = C - 1$): for each $u \in \mathbb{R}^{r_{\mathrm{task}}}$ with $\tilde{w}_c$ the constant value of $U_\mu u$ on $I_c$ ($\sum_c \mu(V_c)\tilde{w}_c = 0$, $\sum_c \mu(V_c)\tilde{w}_c^2 = \|u\|_2^2$), set $M_0 u := \sum_{c=1}^C \mu(V_c)\tilde{w}_c \bar{x}_c^\pi = \sum_{c=1}^C \mu(V_c)\tilde{w}_c(\bar{x}_c^\pi - \bar{x}_\mu^\pi)$ ($\bar{x}_\mu^\pi := \sum_c \mu(V_c)\bar{x}_c^\pi$) and $\tilde{E} u := \sum_{c=1}^C \mu(V_c)\tilde{w}_c(\hat{x}_c^\mu - \bar{x}_c^\pi)$. For every $a \in U_{\mathrm{task}}(\pi)$, event~\textup{(E1)} and variance minimization by $\bar{x}^\pi$ yield $\|M_0^\top a\|_2^2 = \sum_{c=1}^C \mu(V_c)\langle \bar{x}_c^\pi - \bar{x}_\mu^\pi, a\rangle^2 \ge \frac{1}{2}\sum_{c=1}^C \pi_{\mathrm{val}}(c)\langle \bar{x}_c^\pi - \bar{x}_\mu^\pi, a\rangle^2 \ge \frac{1}{2}\sum_{c=1}^C \pi_{\mathrm{val}}(c)\langle \bar{x}_c^\pi - \bar{x}^\pi, a\rangle^2 = \frac{1}{2}\|X_{\mathrm{val}}(\pi)^\top a\|_2^2 \ge \sigma_{\mathrm{val},0}^2\|a\|_2^2$ with $\sigma_{\mathrm{val},0} := \frac{1}{\sqrt{2}}\sigma_{\min}(X_{\mathrm{val}}(\pi)) > 0$. Since $\mathrm{ran}(M_0) \subseteq U_{\mathrm{task}}(\pi)$ and $\dim U_{\mathrm{task}}(\pi) = r_{\mathrm{task}}$, transpose operator-norm equality gives $\|M_0 u\|_2 \ge \sigma_{\mathrm{val},0}\|u\|_2$ for all $u \in \mathbb{R}^{r_{\mathrm{task}}}$. Meanwhile Cauchy--Schwarz yields $\|\tilde{E} u\|_2 \le \|E\|_F\|u\|_2$ and $\|P_{U_{\mathrm{low}}}\tilde{E} u\|_2 \le \|E_\parallel\|_F\|u\|_2$ for $\|E\|_F^2 := \|E_\parallel\|_F^2 + \|E_\perp\|_F^2$. Under $U_{\mathrm{task}}(\pi) \subseteq U_{\mathrm{low}}$ ($P_{U_{\mathrm{low}}} M_0 = M_0$), event~\textup{(E5)} and~\eqref{eq:ch17-cylindrical-sample} give $\|E_\parallel\|_F \le \frac{1}{5}\sigma_{\min}(X_{\mathrm{val}}(\pi))$ (since $25\cdot 10 = 250$), so orthogonality and the reverse triangle inequality yield
  \begin{align*}
    \|X_{\mathrm{val}}(\mu) u\|_2
    &\;\ge\; \|P_{U_{\mathrm{low}}} X_{\mathrm{val}}(\mu) u\|_2
     \;=\; \|(M_0 + P_{U_{\mathrm{low}}}\tilde{E}) u\|_2 \\
    &\;\ge\; \|M_0 u\|_2 - \|P_{U_{\mathrm{low}}}\tilde{E} u\|_2
     \;\ge\; \bigl(\sigma_{\mathrm{val},0} - \|E_\parallel\|_F\bigr)\|u\|_2 \\
    &\;\ge\; \Bigl(\frac{1}{\sqrt{2}} - \frac{1}{5}\Bigr)\sigma_{\min}(X_{\mathrm{val}}(\pi))\|u\|_2
     \;\ge\; \frac{1}{2}\sigma_{\min}(X_{\mathrm{val}}(\pi))\|u\|_2
  \end{align*}
  for every $u \in \mathbb{R}^{r_{\mathrm{task}}}$. Equivalently, $X_{\mathrm{val}}(\mu)^\top X_{\mathrm{val}}(\mu) \succeq (\sigma_{\mathrm{val},0} - \|E_\parallel\|_F)^2 I_{r_{\mathrm{task}}} \succeq \frac{1}{4}\sigma_{\min}(X_{\mathrm{val}}(\pi))^2 I_{r_{\mathrm{task}}}$ in Gram Loewner order, establishing $\sigma_{\min}(X_{\mathrm{val}}(\mu)) \ge \frac{1}{2}\sigma_{\min}(X_{\mathrm{val}}(\pi))$. When $U_{\mathrm{task}}(\pi) \not\subseteq U_{\mathrm{low}}$, omitting $P_{U_{\mathrm{low}}}$ bounds $\|(M_0 + \tilde{E}) u\|_2 \ge (\sigma_{\mathrm{val},0} - \|E\|_F)\|u\|_2$ identically via~\textup{(E5)+(E6)}. In Theorem~\ref{thm:ch17-cylindrical-collapse} ($U_{\mathrm{low}} = U_{\mathrm{task}}(\pi)$, $r_{\mathrm{low}} = r_{\mathrm{out}} = C - 1$), take any unit vector $v = X_{\mathrm{val}}(\mu) u \in U_{\mathrm{task}}(\mu)$ ($\|u\|_2 \le 2\sigma_{\min}(X_{\mathrm{val}}(\pi))^{-1}$). With the same $\tilde{w}_c$, $v = \sum_c \mu(V_c)\tilde{w}_c \hat{x}_c^\mu$. Since $\sum_c \mu(V_c)\tilde{w}_c \bar{x}_c^\pi = \sum_c \mu(V_c)\tilde{w}_c(\bar{x}_c^\pi - \bar{x}^\pi) \in U_{\mathrm{task}}(\pi)$, applying $P_{U_{\mathrm{task}}(\pi)^\perp}$ annihilates this term identically, and Cauchy--Schwarz with~\textup{(E5)+(E6)} gives
  \begin{align*}
    \|P_{U_{\mathrm{task}}(\pi)^\perp} v\|_2
    &\;=\; \Bigl\|P_{U_{\mathrm{task}}(\pi)^\perp}\sum_{c=1}^C \mu(V_c)\tilde{w}_c(\hat{x}_c^\mu - \bar{x}_c^\pi)\Bigr\|_2 \\
    &\;\le\; \|u\|_2\,\|E\|_F
    \;\le\; \frac{2}{\sigma_{\min}(X_{\mathrm{val}}(\pi))}\sqrt{\frac{10(\sigma_{\parallel,\pi}^2 + \sigma_{\perp,\pi}^2)}{\pi_{\min,\pi}\,\delta_{\mathrm{data}}\,N}},
  \end{align*}
  proving~\eqref{eq:ch17-subspace-angle} (dropping to $\le \frac{2}{5}$ once $N \ge \frac{250(\sigma_{\parallel,\pi}^2 + \sigma_{\perp,\pi}^2)}{\pi_{\min,\pi}\delta_{\mathrm{data}}\sigma_{\min}(X_{\mathrm{val}}(\pi))^2}$). Under isotropic nuisance covariance $\mathrm{Cov}_{\pi_c}(x_\perp) \preceq \sigma_0^2 P_{U_{\mathrm{low}}^\perp}$, trace--rank duality on $Q_{0,\mu} \in \mathbb{R}^{d \times r_{\mathrm{out}}}$ yields
  \[
    \mathbb{E}_{\pi_c}\bigl[\|Q_{0,\mu}^\top(x_\perp - \mu_{\perp,c})\|_2^2\bigr]
    \;=\; \tr\bigl(Q_{0,\mu}^\top \mathrm{Cov}_{\pi_c}(x_\perp) Q_{0,\mu}\bigr)
    \;\le\; \sigma_0^2\,\|P_{U_{\mathrm{low}}^\perp} Q_{0,\mu}\|_F^2
    \;\le\; r_{\mathrm{out}}\,\sigma_0^2\,\sin^2\theta_0.
  \]
  In Proposition~\ref{prop:ch17-multifactor-ambient-collapse} ($r_{\mathrm{low}} = r_{\mathrm{factor}} \ge r_{\mathrm{out}}$), $\theta_0$ denotes the principal angle between the active $r_{\mathrm{low}}$-dimensional coherent bundle frame and $U_{\mathrm{low}}$.

  Next, Theorem~\ref{thm:ch10-autonomous-m2-cesgd}\textup{(2)} hits $\mathcal{L}_{\mathrm{CE}}(\theta_{\tau_{\mathrm{ep}}}) \le \varepsilon_{\mathrm{goal}} < \pi_{\min,\pi}/8$ at $\tau_{\mathrm{ep}} \le E_1 + E_2$. On the pointwise bulk event $E_{\mathrm{bulk}}^{\mathrm{pt}} := \{x \in \mathbb{R}^d : \forall\,\ell \in [L],\; |S_\ell^{\mathrm{pt}}(x)| \le \frac{1}{2}\rho_{\mathrm{out}}^{\mathrm{pt}} m_\ell\}$ ($E_{\mathrm{bulk},c}^{\mathrm{pt}} := V_c \cap E_{\mathrm{bulk}}^{\mathrm{pt}}$, $I_c^{\mathrm{bulk}} := I_c \cap E_{\mathrm{bulk}}^{\mathrm{pt}}$), classes with $\mu_{\omega_{\mathrm{data}},c}(E_{\mathrm{bulk},c}^{\mathrm{pt}}) < \frac{1}{2}$ satisfy $2\mu_{\omega_{\mathrm{data}},c}((E_{\mathrm{bulk},c}^{\mathrm{pt}})^c) > 1$ and are absorbed by the tail term. Classes with $\mu_{\omega_{\mathrm{data}},c}(E_{\mathrm{bulk},c}^{\mathrm{pt}}) \ge \frac{1}{2}$ satisfy $\mu(I_c^{\mathrm{bulk}}) \ge \frac{1}{2}\mu(V_c) \ge \frac{1}{4}\pi_{\min,\pi}$, so Jensen's inequality gives $\ell_{\mathrm{CE}}(\hat{f}_{V_c}^{\mu,\mathrm{bulk}}, c) \le 4\varepsilon_{\mathrm{goal}}/\pi_{\min,\pi} < \frac{1}{2}$ and hence $\gamma_{\mathrm{margin}}(\hat{f}_{V_c}^{\mu,\mathrm{bulk}}, c) \ge \gamma_{\mathrm{tr}}^{\mathrm{bulk}} := \log(\pi_{\min,\pi}/(8\varepsilon_{\mathrm{goal}}))$ via $e^u - 1 \le 2u$ on $[0, 1]$.

  By Steiner--Pythagoras, Jensen's inequality, $\pi_{\mathrm{val}}(c) \le 2\mu(V_c) \le 4\mu(I_c^{\mathrm{bulk}})$, and events~\textup{(E3)--(E4)},
  \begin{align*}
    \sum_{c=1}^C \pi_{\mathrm{val}}(c)\,\mathbb{E}_{x \sim \pi_c}\bigl[\|x_\parallel - \hat{x}_{c,\parallel}^{\mu,\mathrm{bulk}}\|_2^2\bigr]
    &\;\le\; \sigma_{\parallel,\pi}^2 + 4\cdot\frac{1}{N}\sum_{s=1}^N \|x_{s,\parallel} - \mu_{\parallel,y_s}\|_2^2 \\
    &\;\le\; \Bigl(1 + \frac{40}{\delta_{\mathrm{data}}}\Bigr)\sigma_{\parallel,\pi}^2
    \;=\; \delta_{\parallel,\mathrm{mix}}^2, \\
    \sum_{c=1}^C \pi_{\mathrm{val}}(c)\,\mathbb{E}_{x \sim \pi_c}\bigl[\|x_\perp - \hat{x}_{c,\perp}^{\mu,\mathrm{bulk}}\|_2^2\bigr]
    &\;\le\; \sigma_{\perp,\pi}^2 + 4\cdot\frac{1}{N}\sum_{s=1}^N \|x_{s,\perp} - \mu_{\perp,y_s}\|_2^2 \\
    &\;\le\; \Bigl(1 + \frac{40}{\delta_{\mathrm{data}}}\Bigr)\sigma_{\perp,\pi}^2
    \;=\; \delta_{\perp,\mathrm{mix}}^2.
  \end{align*}
  On $E_{\mathrm{bulk},c}^{\mathrm{pt}}$, writing $\gamma_{\mathrm{tr}}^{\mathrm{bulk}} - \gamma_{\mathrm{test}} = \theta_{\mathrm{gap}}\gamma_{\mathrm{tr}}^{\mathrm{bulk}} > 0$ and applying Lemma~\ref{lem:ch16-valley-test-ceiling}\textup{(1)}'s $\sqrt{2}$-Lipschitz margin stability gives $\mathbf{1}\{\gamma_{\mathrm{margin}}(\bar{f}_{\theta_{\tau_{\mathrm{ep}}}}(x), c) \le \gamma_{\mathrm{test}}\} \le \frac{2}{\theta_{\mathrm{gap}}^2(\gamma_{\mathrm{tr}}^{\mathrm{bulk}})^2}\|\bar{f}_{\theta_{\tau_{\mathrm{ep}}}}(x) - \hat{f}_{V_c}^{\mu,\mathrm{bulk}}\|_2^2$. Taking $\mathbb{E}_{\pi_c}$ and adding both bulk-tail terms yields~\eqref{eq:ch17-cylindrical-risk} (closed by Lemma~\ref{lem:ch16-l2-markov-bulk-tail} under $\eta_{\mathrm{c},0}$, and vanishing identically under $M_{\mathrm{wc}}$). Dividing $m_L\|P_C W_{\mathrm{out}}(\tau_{\mathrm{ep}})\|_{\mathrm{op}}^2$ by $(\gamma_{\mathrm{tr}}^{\mathrm{bulk}})^2 \ge c_{\mathrm{sig}}^2\sigma_{\min}(W_{\mathrm{out},\mathrm{coh}})^2\lambda_{\mathrm{coh}}^{2L}$ cancels $\sigma_{\min}(W_{\mathrm{out},\mathrm{coh}})^2 > 0$ into $C_{\mathrm{read}}^{\mathrm{macro}} := 2\kappa_{\mathrm{out}}^2/(\theta_{\mathrm{gap}}^2 c_{\mathrm{sig}}^2)$. On strict subsets $E_{\mathrm{bulk}}^{\mathrm{pt}} \subsetneq \mathbb{R}^d$, absorbing the indicator cross term sets $(\tilde{\delta}_\parallel^2, \tilde{\delta}_\perp^2) = (2\delta_{\parallel,\mathrm{mix}}^2, 2\delta_{\perp,\mathrm{mix}}^2)$ (tightening to $(\delta_{\parallel,\mathrm{mix}}^2, \delta_{\perp,\mathrm{mix}}^2)$ under $M_{\mathrm{wc}}$). For Corollary~\ref{cor:ch17-pure-transverse-depth} ($\eta_{\mathrm{c}} = 0, b_1 = 0, \sin\theta_0 = 0$), Proposition~\ref{prop:ch16-wall2-eintra} gives~\eqref{eq:ch17-cylindrical-trans-filter} and~\eqref{eq:ch17-log-depth}. In the general case, rotating $v = v_{\parallel,\pi} + v_{\perp,\pi}$ onto $U_{\mathrm{low}}(\mu) := \mathrm{col}(Q_{0,\mu})$ via $\|P_{U_{\mathrm{low}}(\mu)} P_{U_{\mathrm{low}}^\perp}\|_{\mathrm{op}} = \sin\theta_0$ gives $\delta_{\parallel,\mu}^2 \le 2\tilde{\delta}_\parallel^2 + 2(\sin^2\theta_0)\tilde{\delta}_\perp^2$ and $\delta_{\perp,\mu}^2 \le 2(\sin^2\theta_0)\tilde{\delta}_\parallel^2 + 2\tilde{\delta}_\perp^2$, sharpened under isotropic nuisance covariance in Remark~\ref{rem:ch17-isotropic-nuisance-bonus} to $\delta_{\parallel,\mu}^2 \le 2\tilde{\delta}_\parallel^2 + 2 c_{\mathrm{bulk}}(\sin^2\theta_0)\bigl(r_{\mathrm{out}}\sigma_0^2 + \delta_{\perp,\mathrm{emp}}^2\bigr)$ by Steiner--Pythagoras and the trace--rank bound above. Substituting into Proposition~\ref{prop:ch16-wall2-eintra}\textup{(1)} at $\lambda_{\mathrm{ub}} = \lambda_+^{\mathrm{Per}}$ yields~\eqref{eq:ch17-cylindrical-gen-filter}. \hfill$\blacksquare$
\end{enumerate}

\paragraph{Proof of Theorem~\ref{thm:ch17-hierarchical-quotient-collapse}, Lemma~\ref{lem:ch17-quotient-telescope}, Theorem~\ref{thm:ch17-terminal-macro-valley-enclosure}, and Theorem~\ref{thm:ch17-xor-tree-staircase-boundary}.}
\begin{enumerate}[label=\textup{(\arabic*)},leftmargin=2em,itemsep=2pt,topsep=2pt]
  \item \emph{Theorem~\ref{thm:ch17-hierarchical-quotient-collapse} (product-to-sum covering factorization and spectral cutoff at fixed semantic resolution $\delta_{\mathrm{sem}}$):}
  \textup{(1)}~For the upper bound, the Cartesian product of minimal $\delta_{\mathrm{sem}}$-covers of $(\mathcal{F}_\ell, d_\ell)$ has cardinality $\prod_{\ell=1}^L M_\ell$ and covers $\prod_{\ell=1}^L \mathcal{F}_\ell$ within radius $\delta_{\mathrm{sem}}$ in $d_{\max}$. For the lower bound, let $P_\ell \subseteq \mathcal{F}_\ell$ be a maximal $2\delta_{\mathrm{sem}}$-separated subset of size $\mathcal{M}(\mathcal{F}_\ell, d_\ell, 2\delta_{\mathrm{sem}})$; then $\prod_{\ell=1}^L P_\ell$ is $2\delta_{\mathrm{sem}}$-separated in $d_{\max}$, so no closed $d_{\max}$-ball of radius $\delta_{\mathrm{sem}}$ contains two distinct points of $\prod_{\ell=1}^L P_\ell$ by the triangle inequality, giving $M_{\mathrm{flat}} \ge \prod_{\ell=1}^L |P_\ell|$. Since $d_2 \ge d_{\max}$, every $d_2$-$\delta_{\mathrm{sem}}$-ball lies inside a $d_{\max}$-$\delta_{\mathrm{sem}}$-ball, giving $\mathcal{N}(\prod_\ell \mathcal{F}_\ell, d_2, \delta_{\mathrm{sem}}) \ge M_{\mathrm{flat}}$. On $\prod_{\ell=1}^L B_2^{r_\ell}(R_\ell)$, volume comparison gives $M_{\mathrm{flat}} \ge \prod_{\ell=1}^L (R_\ell/\delta_{\mathrm{sem}})^{r_\ell}$ and $M_\ell \le (1 + 2R_\ell/\delta_{\mathrm{sem}})^{r_\ell}$.
  \textup{(2)}~Summing $|S_{\ell-1}|\cdot|\widehat{\mathcal{F}}_\ell| = |S_{\ell-1}|M_\ell$ across $\ell \in [L]$ with $|S_0| = 1$ and $|S_{\ell-1}| \le S_{\max}$ ($2 \le \ell \le L$) yields~\eqref{eq:ch17-chain-sum}.
  \textup{(3)}~Immediate from Theorems~\ref{thm:10-4-dag}\textup{(2)} ($r_0 \le r < R$) and~\ref{thm:10-5-bundling}\textup{(2)}.

  \item \emph{Lemma~\ref{lem:ch17-quotient-telescope} and Theorem~\ref{thm:ch17-terminal-macro-valley-enclosure} (serial Stage-1 $\to$ Stage-2 quotient telescope and $M_{\mathrm{final}} = C$ enclosure):}
  \emph{Lemma~\ref{lem:ch17-quotient-telescope}:}~Along the serial chain $g_L \circ \cdots \circ g_1$ with Borel-measurable quotient maps $q_\ell$, define $z_0(x_\parallel) := x_\parallel$, $z_\ell(x_\parallel) := q_\ell(z_{\ell-1}(x_\parallel))$, $G_{\ell+1:L} := g_L \circ \cdots \circ g_{\ell+1}$ ($G_{L+1:L} := \mathrm{id}$), and $u_\ell(x) := G_{\ell+1:L}(z_\ell(x_\parallel))$ (using $x_\parallel + \mu_{\perp,c}$ inside $g_1$ for pure Stage-2 defects). Then $u_0(x) = \tilde{h}_L(x)$, $u_L(x) = h_L^*(x_\parallel)$ is constant on each $V_c$, and by definition of $\Gamma_{\ell \to L}$ ($\Gamma_{L \to L} := 1$),
  \begin{align*}
    \|\tilde{h}_L(x_\parallel + \mu_{\perp,c}) - h_L^*(x_\parallel)\|_2
    &\;\le\; \sum_{\ell=1}^L \|u_{\ell-1}(x) - u_\ell(x)\|_2 \\
    &\;=\; \sum_{\ell=1}^L \|G_{\ell+1:L}(g_\ell(z_{\ell-1})) - G_{\ell+1:L}(q_\ell(z_{\ell-1}))\|_2 \\
    &\;\le\; \sum_{\ell=1}^L \Gamma_{\ell \to L}\,\varepsilon_{\mathrm{leak},\ell}(x).
  \end{align*}
  Since $\bar{h}_c^\pi = \mathbb{E}_{\pi_c}[\tilde{h}_L]$ minimizes $L^2(\pi_c)$ distance to $\tilde{h}_L$ and $h_L^*$ is constant on $V_c$, Minkowski's inequality gives
  \begin{align*}
    \bigl(\mathcal{E}_{\mathrm{intra},c}^{\mathrm{feat}}(\tilde{h}_L; \bar{h}_c^\pi)\bigr)^{\!1/2}
    &\;=\; \|\tilde{h}_L - \bar{h}_c^\pi\|_{L^2(\pi_c)} \\
    &\;\le\; \|\tilde{h}_L - h_L^*\|_{L^2(\pi_c)}
    \;\le\; \sum_{\ell=1}^L \Gamma_{\ell \to L}\|\varepsilon_{\mathrm{leak},\ell}\|_{L^2(\pi_c)}.
  \end{align*}
  For $\hat{h}_c^\mu$, Bochner--Jensen gives $(\mathcal{E}_{\mathrm{intra},c}^{\mathrm{feat}}(\tilde{h}_L; \hat{h}_c^\mu))^{1/2} \le \|\tilde{h}_L(x) - \tilde{h}_L(x')\|_{L^2(\pi_c \otimes \mu_c)} \le \|\tilde{h}_L - h_L^*\|_{L^2(\pi_c)} + \|\tilde{h}_L - h_L^*\|_{L^2(\mu_c)}$, establishing~\eqref{eq:ch17-quotient-telescope}. On full ambient inputs $x = x_\parallel + x_\perp$ in width-normalized norms, the triangle inequality adds $m_L^{-1/2}\|G_{2:L}(g_1(x_\parallel + x_\perp)) - G_{2:L}(g_1(x_\parallel + \mu_{\perp,c}))\|_2 \le \Gamma_{\perp,1\to L}\|x_\perp - \mu_{\perp,c}\|_2$. Indeed, seeding $(\eta_{\mathrm{c},1}, \hat{c}_{\mathrm{trans},1})\|x_\perp - \mu_{\perp,c}\|_2$ into Proposition~\ref{prop:ch16-wall2-eintra} with $S_L := (\lambda_+^{\mathrm{Per}})^{L-1}(\eta_{\mathrm{c},1} + \frac{\eta_{\mathrm{c}}\hat{c}_{\mathrm{trans},1}}{\lambda_+^{\mathrm{Per}} - c_{\mathrm{trans}}})\|x_\perp - \mu_{\perp,c}\|_2$ gives $\delta_{\parallel,L} \le S_L$ and $\delta_{\perp,L} \le c_{\mathrm{trans}}^{L-1}\hat{c}_{\mathrm{trans},1}\|x_\perp - \mu_{\perp,c}\|_2 + \frac{b}{\lambda_+^{\mathrm{Per}} - c_{\mathrm{trans}}} S_L$, whence $\sqrt{\delta_{\parallel,L}^2 + \delta_{\perp,L}^2} \le \Gamma_{\perp,1\to L}\|x_\perp - \mu_{\perp,c}\|_2$.

  For the suffix bound~\eqref{eq:ch17-exact-ccoup}, evaluate $\eta_{\mathrm{c}}$ globally under $M_{\mathrm{wc}}$ ($\eta_{\mathrm{c}} = c_{\mathrm{trans}}$ on $\mathbb{R}^{m_{\ell-1}} \times \mathbb{R}^{m_{\ell-1}}$, sharpening to $\eta_{\mathrm{c},0}$ on $E_{\mathrm{bulk}}^{\mathrm{pt}} \times E_{\mathrm{bulk}}^{\mathrm{pt}}$). Seeding any transverse defect $d_\ell(x) \perp Q_\ell$ as $(\delta_{\parallel,\ell}, \delta_{\perp,\ell}) = (0, \varepsilon_{\mathrm{leak},\ell}(x))$ into Proposition~\ref{prop:ch16-wall2-eintra} over the remaining $L - \ell$ stages gives
  \begin{align*}
    \delta_{\parallel,L}
    &\;\le\; (\lambda_+^{\mathrm{Per}})^{L-\ell}\,\frac{\eta_{\mathrm{c}}}{\lambda_+^{\mathrm{Per}} - c_{\mathrm{trans}}}\,\varepsilon_{\mathrm{leak},\ell}(x), \\
    \delta_{\perp,L}
    &\;\le\; c_{\mathrm{trans}}^{L-\ell}\,\varepsilon_{\mathrm{leak},\ell}(x)
      + \frac{b}{\lambda_+^{\mathrm{Per}} - c_{\mathrm{trans}}}\,
      (\lambda_+^{\mathrm{Per}})^{L-\ell}\,
      \frac{\eta_{\mathrm{c}}}{\lambda_+^{\mathrm{Per}} - c_{\mathrm{trans}}}\,
      \varepsilon_{\mathrm{leak},\ell}(x).
  \end{align*}
  Applying $\sqrt{u^2 + v^2} \le |u| + |v|$ and dividing by $\lambda_{\mathrm{coh}}^{L-\ell}$ yields~\eqref{eq:ch17-exact-ccoup}, and summing the geometric series over $\ell \in [L]$ under $0 \le c_{\mathrm{trans}} < \lambda_{\mathrm{coh}}$ gives the two-branch sum directly.

  \emph{Theorem~\ref{thm:ch17-terminal-macro-valley-enclosure}\textup{(1)}--\textup{(2)}:}~On the uncut $C$-fiber partition $\{V_c\}_{c=1}^C$ ($M_{\mathrm{final}} = C$), Lemma~\ref{lem:ch16-macro-valley-concentration}\textup{(2)} gives Chernoff failure $\le 2 C e^{-N\pi_{\min,\pi}/12} \le \delta_{\mathrm{data}}$ under~\eqref{eq:ch17-terminal-c-sample} and annihilates $\mathcal{E}_{\mu_c}(\hat{f}_c^{\mu,\mathrm{bulk}}) \equiv 0$, so Proposition~\ref{prop:ch16-snr-bridge} yields~\eqref{eq:ch17-terminal-c-risk}. For~\eqref{eq:ch17-serial-stage12-risk}, either \textup{(a)}~the standalone $2$-event split at $N \ge \lceil\frac{12}{\pi_{\min,\pi}}\log\frac{12 C}{5\delta_{\mathrm{data}}}\rceil$ ($\frac{5}{6}\delta_{\mathrm{data}}$ Chernoff, $\frac{1}{6}\delta_{\mathrm{data}}$ Markov) gives
  \begin{align*}
    \sum_{c=1}^C \pi_{\mathrm{val}}(c)\bigl(\|x_\perp - \mu_{\perp,c}\|_{L^2(\pi_c)}
      + \|x_\perp - \mu_{\perp,c}\|_{L^2(\mu_c^{\mathrm{bulk}})}\bigr)^2
    &\;\le\; 2\sigma_{\perp,\pi}^2 + 8\cdot\frac{1}{N}\sum_{s=1}^N \|x_{s,\perp} - \mu_{\perp,y_s}\|_2^2 \\
    &\;\le\; \Bigl(2 + \frac{48}{\delta_{\mathrm{data}}}\Bigr)\sigma_{\perp,\pi}^2
    \;=\; \delta_{\perp,\mathrm{mix},\mathrm{s2}}^2,
  \end{align*}
  or \textup{(b)}~Stage~1's $6$-event split at $N \ge N_{\min}^{\mathrm{macro}}$~\eqref{eq:ch17-cylindrical-sample} gives $\delta_{\perp,\mathrm{mix},\mathrm{s2}}^2 = 2\delta_{\perp,\mathrm{mix}}^2 = (2 + \frac{80}{\delta_{\mathrm{data}}})\sigma_{\perp,\pi}^2$. Applying Minkowski's inequality in $\ell^2(\pi_{\mathrm{val}})$, absorbing $\mu_c(E_{\mathrm{bulk},c}^{\mathrm{pt}}) \ge \frac{1}{2}$ into $c_{\mathrm{bulk}} \in \{1, 2\}$, and substituting into~\eqref{eq:ch17-terminal-c-risk} establishes~\eqref{eq:ch17-serial-stage12-risk}.

  \item \emph{Theorem~\ref{thm:ch17-xor-tree-staircase-boundary} (binary XOR-tree impossibility versus two-stage staircase exposure sufficiency):}
  \textup{(1)}~Fix $L \ge 2$ and $d = 2^L \ge 4$ on $X = \{\pm 1\}^d$ with $\pi = \mathrm{Unif}(\{\pm 1\}^d)$ and normalized Hamming-distance-$1$ hypercube Laplacian $L_{\mathrm{sym}} = I - \frac{1}{d} A_{\mathrm{cube}}$ (Walsh--Hadamard shell eigenvalues $\lambda_r = 2r/d$ for $r \in \{0, \dots, d\}$, $\lambda_1 = 2/d$, $\lambda_{\max} = 2$). Define the depth-$L$ binary tree $T_{\mathrm{XOR}}$ recursively by $u_j^{(0)}(x) := x_j$ ($j \in [2^L]$) and $u_j^{(\ell)}(x) := q_{\mathrm{XOR}}(u_{2j-1}^{(\ell-1)}(x), u_{2j}^{(\ell-1)}(x)) = u_{2j-1}^{(\ell-1)}(x)\,u_{2j}^{(\ell-1)}(x) \in \{\pm 1\}$ for $\ell \in [L]$ and $j \in [2^{L-\ell}]$. Parallel tree level $\ell \in [L]$ contains $n_\ell := 2^{L-\ell}$ internal binary XOR gates, each acting on $M_\ell^{\mathrm{node}} = |\{\pm 1\}^2| = 4$ local input states, so the finite geometric series gives
  \[
    \sum_{\ell=1}^L n_\ell\,M_\ell^{\mathrm{node}}
    \;=\; 4\sum_{\ell=1}^L 2^{L-\ell}
    \;=\; 4\sum_{r=0}^{L-1} 2^r
    \;=\; 4(2^L - 1)
    \;=\; 4(d - 1)
    \;<\; 2^d
  \]
  (for $L = 2$, $4(4 - 1) = 12 < 16 = 2^4$, and by induction $4(2^{L+1} - 1) \le 3\cdot 4(2^L - 1) < (2^d)^2 = 2^{2d}$). Serializing $T_{\mathrm{XOR}}$ leaf-by-leaf as a depth-$d$ sequential chain in Definition~\ref{def:ch17-hierarchical-quotient} ($s_1 = x_1$, $s_\ell = s_{\ell-1} x_\ell \in \{\pm 1\}$ for $2 \le \ell \le d$, $|S_0| = 1$, $|S_{\ell-1}| = 2$ for $\ell \ge 2$, $M_\ell = 2$) likewise yields $M_{\mathrm{hier}}^{\mathrm{chain}} = 2 + 4(d - 1) = 4d - 2 < 2^d$ for all $L \ge 2$ in Theorem~\ref{thm:ch17-hierarchical-quotient-collapse}\textup{(2)}.

  By induction on $\ell \in \{0, \dots, L\}$, each level-$\ell$ gate computes the disjoint $2^\ell$-bit parity character $u_j^{(\ell)}(x) = \prod_{i=(j-1)2^\ell + 1}^{j\cdot 2^\ell} x_i$, which lies strictly inside Walsh--Hadamard shell $r_\ell = 2^\ell$ ($\mathcal{Q}_{2^\ell} u_j^{(\ell)} = u_j^{(\ell)}$ and $\mathcal{Q}_r u_j^{(\ell)} = 0$ for all $r \neq 2^\ell$, leaking past every shell cut $r_0 < 2^\ell$). At the root $\ell = L$, $y(x) = u_1^{(L)}(x) = \prod_{i=1}^d x_i$ concentrates $100\%$ of its $L^2(\pi)$ norm in the top shell $r_L = d$ ($\|\mathcal{Q}_d y\|_{L^2(\pi)}^2 = \|y\|_{L^2(\pi)}^2 = 1$, $P_{r_0} y = 0$ for every coarse cut $0 \le r_0 < d$). The root target therefore violates the coarse-shell containment $V_y \le V_{r_0}$ of Theorem~\ref{thm:10-5-bundling}\textup{(2)} and triggers the fine-shell leakage converse of Theorem~\ref{thm:10-5-bundling}\textup{(3)}, yielding $D_{\mathrm{Lap}}(y) = d/d = 1$ and $E_{\mathrm{coh}} = 0$ by Proposition~\ref{prop:ch17-parity-witness}. Because $d = 2^L \ge 4$, $\pi(y = +1) = \pi(y = -1) = \frac{1}{2}$, and for every $j \in [d]$ the complement $[d]\setminus\{j\}$ has size $d - 1 \ge 3 > 0$, giving $\mathbb{E}_\pi[y(x) x_j] = \mathbb{E}_\pi[\prod_{i \neq j} x_i] = 0$ and hence $X_{\mathrm{val}}(\pi) = 0$. Moreover, for every pair $(j, m) \in [d]^2$, $x_j^2 \equiv 1$ gives $\mathbb{E}[x_j^2 \mid y = \pm 1] = 1$ when $j = m$, whereas for $j \neq m$ the set $[d]\setminus\{j, m\}$ has size $d - 2 \ge 2 > 0$, giving $\mathbb{E}_\pi[y(x) x_j x_m] = \mathbb{E}_\pi[\prod_{i \notin \{j, m\}} x_i] = 0$ and $\mathbb{E}_\pi[x_j x_m] = 0$. Using $\mathbf{1}\{y = \pm 1\} = \frac{1}{2}(1 \pm y)$ yields
  \[
    \mathbb{E}[x_j x_m \mid y = \pm 1]
    \;=\; 2\,\mathbb{E}_\pi\!\bigl[\tfrac{1}{2}(1 \pm y(x))\,x_j x_m\bigr]
    \;=\; \mathbb{E}_\pi[x_j x_m] \pm \mathbb{E}_\pi[y(x) x_j x_m]
    \;=\; \delta_{jm},
  \]
  so $\Sigma_+(\pi) = I_d = \Sigma_-(\pi)$ and $\Delta\Sigma_{\mathrm{val}}(\pi) = \Sigma_+(\pi) - \Sigma_-(\pi) = 0$ identically. Finally, every embedded depth-$r$ XOR subtree ($1 \le r \le L$, $k := 2^r \le d$) supported on an unknown $k$-leaf subset $S^* \in \binom{[d]}{k}$ has linear local table size $4(k - 1) \le 4(d - 1) = O(d)$, vanishing first-order contrast $X_{\mathrm{val}} = 0$ for all $1 \le r \le L$, and vanishing second-order contrast $\Delta\Sigma_{\mathrm{val}} = 0$ for all $2 \le r \le L$. By Lemma~\ref{lem:ch17-subset-enumeration-barrier}\textup{(1),(3)--(4)} (with $\binom{d}{d} = 1 = (d/d)^d$ at $r = L$), $T$ adaptive single-subset correlation probes satisfy $\mathbb{P}[E_{\mathrm{hit}}] \le T/\binom{d}{k}$ and $\mathbb{P}[\hat{S} = S^*] \le (T + 1)/\binom{d}{k}$, forcing $T > \frac{1}{2}\binom{d}{k} \ge \frac{1}{2}(d/k)^k$ to hit $S^*$ with probability $> 1/2$ and $T \ge \lfloor\frac{1}{2}\binom{d}{k}\rfloor$ for any adaptive estimator $\hat{S}$ to succeed with probability $> 1/2$.

  \textup{(2)}~Conversely, consider a two-stage coarse-plus-multimodal-fine staircase Data-DAG satisfying Theorem~\ref{thm:10-4-dag}\textup{(2)}'s sub-gap separation $\varepsilon < \lambda_{r+1} - \lambda_r$ and Theorem~\ref{thm:10-5-bundling}\textup{(2)}'s low-order shell exposure: a first-order exposed coarse stage ($\sigma_{\min}(X_{\mathrm{val},C}) > 0$ across $C \ge 2$ macro-classes) followed on an orthogonal fine subspace $\mathcal{U}_F = \mathrm{col}(U_F) \perp \mathrm{col}(X_{\mathrm{val},C})$ ($1 \le P \le d$, orthonormal frame $U_F \in \mathbb{R}^{d \times P}$, $U_F^\top U_F = I_P$) by a zero-centroid $2^P$-pocket local quotient ($X_{\mathrm{val},F} = 0$, pocket scale $R_U > 0$, transverse bound $\|x_\perp\|_2 \le \rho$, $U_F^\top\Delta\Sigma_{\mathrm{val},F}\,U_F = (R_U^2/P) I_P \succ 0$, flat pocket count $M_{\mathrm{flat}} \ge 2^P$). In Era~1, Proposition~\ref{prop:ch17-spectral-search-collapse} aligns step-$0$ Cross-Hessian shear directly with $\mathrm{col}(X_{\mathrm{val},C})$ without $\binom{d}{r_{\mathrm{out}}}$ subset search, while orthogonal dormant fibers in $\ker J_{\mathrm{coarse}}(\theta_t)$ remain locked (Theorem~\ref{thm:ch10-bregman-margin-loss}\textup{(2)}). Once the coarse margin reaches $\gamma_C \ge \log\bigl(4(C - 1)\max(1, B_{\mathrm{back}})/q_{F,\min}\bigr)$, Theorem~\ref{thm:ch10-bregman-margin-loss}\textup{(3)} and Propositions~\ref{prop:ch13-exponential-vs-quadratic}\textup{(2)} and~\ref{prop:ch17-ce-locking} quench the scalar coarse residual mass to $q_C = 1 - p_{y,C} \le (C - 1)e^{-\gamma_C}$ (and $\|r_C\|_2 \le \sqrt{2}(C - 1)e^{-\gamma_C}$), bounding coarse gradient backflow by $B_{\mathrm{back}}\,q_C \le \frac{1}{4}q_{F,\min}$ below the fine second-jet drive $\gamma_F$, while block-Borel Schur annihilation (Supporting Lemma~\ref{thm:ch10-schur-active-coercivity}\textup{(1)}) decouples Era~2 from coarse forward shear. In Era~2, Main Theorem~II (Theorem~\ref{thm:ch15-multimodal-power-folding}\textup{(2)--(3)}) lifts all $2^P$ disconnected positive pockets onto a separated Layer-$1$ representation ($\sigma_{\min}(\hat{H}_{1,\mathrm{val}}) > 0$) in $T_{\mathrm{amp}} = O\bigl(\gamma^{-1}\log(d/P)\bigr)$ amplification steps and $N = O\bigl(P(1 + \rho^2/R_U^2)/\delta_{\mathrm{data}} + C\log(C/\delta_{\mathrm{data}})\bigr)$ samples (for balanced classes $\pi_{\min,\pi} = \Theta(1/C)$), collapsing $M_{\mathrm{flat}} \ge 2^P \to M_{\mathrm{final}} = C$. Main Theorem~I (Theorem~\ref{thm:ch15-unfrozen-euler-ratchet}\textup{(2)}) then drives $\mathcal{L}_{\mathrm{CE}}(\theta_\tau) \le \varepsilon_{\mathrm{goal}}$ and bulk margin $\gamma_{\mathrm{tr}}^{\mathrm{bulk}} > \gamma_{\mathrm{test}}$, and since $\mathcal{E}_{\mu_c}(\hat{f}_c^{\mu,\mathrm{bulk}}) \equiv 0$ on the canonical $M_{\mathrm{final}} = C$ class fibers, Corollary~\ref{cor:ch16-multimodal-folding-enclosure} and Theorem~\ref{thm:ch17-terminal-macro-valley-enclosure}\textup{(1)--(2)} enclose $\mathcal{R}_{\pi,\gamma_{\mathrm{test}}}(f_{\theta_\tau})$ in $(d, 2^P)$-free polynomial samples and $2^P$-free, $O(\gamma^{-1}\log(d/P))$ logarithmic amplification steps. \hfill$\blacksquare$
\end{enumerate}

\paragraph{Proof of Lemma~\ref{lem:ch17-subset-enumeration-barrier} and Propositions~\ref{prop:ch17-spectral-search-collapse} and~\ref{prop:ch17-ce-locking}.}
\begin{enumerate}[label=\textup{(\arabic*)},leftmargin=2em,itemsep=2pt,topsep=2pt]
  \item \emph{Lemma~\ref{lem:ch17-subset-enumeration-barrier}:} For $0 \le j < k \le d$, $(d - j)k - d(k - j) = j(d - k) \ge 0$, so $(d - j)/(k - j) \ge d/k$; multiplying over $j = 0, \dots, k - 1$ proves~\eqref{eq:ch17-binom-lower}. With $2 \le k_{\mathrm{par}} < d$, $M_0 := \binom{d}{k_{\mathrm{par}}} \ge d \ge 3$. For any fixed $S \subseteq [d]$ with $|S| \le k_{\mathrm{par}}$ and $S \neq S^*$, the symmetric difference $S \triangle S^*$ is nonempty, so $\mathbb{E}_{x \sim \mathrm{Unif}(\{\pm 1\}^d)}[y_{S^*}(x)\prod_{i \in S} x_i] = \mathbb{E}[\prod_{i \in S \triangle S^*} x_i] = 0$, whereas it equals $1$ at $S = S^*$. Fix any deterministic adaptive strategy making at most $T$ single-subset probes (randomized strategies follow by averaging over internal coins), and let $S_1^{(0)}, \dots, S_T^{(0)}$ be its probe sequence along the all-zero transcript $(0, \dots, 0)$ (if $T = 0$, no probes are made). The event $E_{\mathrm{hit}}$ that at least one probe hits $S^*$ equals $\bigcup_{t=1}^T \{S^* = S_t^{(0)}\}$, so $\mathbb{P}[E_{\mathrm{hit}}] \le T/M_0$ (with equality for $T \le M_0$ distinct $k_{\mathrm{par}}$-subsets); hence $\mathbb{P}[E_{\mathrm{hit}}] > 1/2$ requires strictly $T > \frac{1}{2}M_0 = \frac{1}{2}\binom{d}{k_{\mathrm{par}}} \ge \frac{1}{2}(d/k_{\mathrm{par}})^{k_{\mathrm{par}}}$. For any adaptive estimator $\hat{S}$, on the complementary all-zero miss event $E_{\mathrm{hit}}^c$ its output equals a single deterministic subset $\hat{S}^{(0)}$ (or averages over a distribution on $\binom{[d]}{k_{\mathrm{par}}}$ independent of $S^*$), so $\mathbb{P}[E_{\mathrm{hit}}^c \wedge \hat{S} = S^*] \le \mathbb{P}[S^* = \hat{S}^{(0)}] \le 1/M_0$ and therefore
  \[
    \mathbb{P}[\hat{S} = S^*] \;\le\; \mathbb{P}[E_{\mathrm{hit}}] + \mathbb{P}[E_{\mathrm{hit}}^c \wedge \hat{S} = S^*] \;\le\; \frac{T + 1}{M_0},
  \]
  attained with equality for $0 \le T < M_0$ when querying $T$ distinct $k_{\mathrm{par}}$-subsets and guessing uniformly among the remaining $M_0 - T$ subsets. Thus $\mathbb{P}[\hat{S} = S^*] > 1/2$ forces strictly $T > \frac{1}{2}M_0 - 1$, equivalently $T \ge \lfloor \frac{1}{2}M_0 \rfloor$ for integer $T$. At $d = 3, k_{\mathrm{par}} = 2$ ($M_0 = 3$), this yields $T > \frac{1}{2} \iff T \ge 1$.
  \item \emph{Proposition~\ref{prop:ch17-spectral-search-collapse}:} Direct instantiation of Lemma~\ref{lem:ch15-three-way-split-budget}\textup{(2)}~\eqref{eq:general-nc-three-way-shear} at $\ell = 1$, $e = 0$ (where $\mathrm{span}\{h_{0,\mathrm{task}}^{(a)}\}_{a=1}^{r_{\mathrm{out}}} = \mathrm{col}(X_{\mathrm{val}}) = U_{\mathrm{task}} \subseteq U_{\mathrm{low}}$, annihilating all $v_\perp \in U_{\mathrm{task}}^\perp$) combined with Theorem~\ref{thm:ch10-autonomous-m2-cesgd} within $E_1 + E_2$ epochs at probability $\ge 1 - \delta_{\mathrm{init}}$ and $(N, K, d, \varepsilon_{\mathrm{goal}})$-free width.
  \item \emph{Proposition~\ref{prop:ch17-ce-locking}:} Applying Proposition~\ref{prop:ch13-exponential-vs-quadratic}\textup{(2)} at $\tau = 1$ and $K = C$ yields~\eqref{eq:ch17-multiclass-quench}, while Theorem~\ref{thm:ch10-bregman-margin-loss}\textup{(2)} locks every dormant kernel fiber $\ker J(\theta_t)$ identically. Solving $(C - 1)e^{-\gamma_0} \le \varepsilon_{\mathrm{q}}$ yields $\gamma_0 \ge \max(0, \log((C - 1)/\varepsilon_{\mathrm{q}}))$. \hfill$\blacksquare$
\end{enumerate}

\paragraph{Proof of Propositions~\ref{prop:ch17-curse-return-converse} and~\ref{prop:ch17-parity-witness}.}
For Proposition~\ref{prop:ch17-curse-return-converse}: in~\textup{(1)}, extending the ambient cover to full rank $r_{\mathrm{low}} = d$ gives $B_{\mathrm{core}} = B_2^d(R_\parallel)$, so every $\delta_\parallel$-ball cover $\{\bar{B}_2^d(v_a, \delta_\parallel)\}_{a=1}^{M_{\mathrm{iso}}}$ obeys $M_{\mathrm{iso}}\delta_\parallel^d \omega_d \ge R_\parallel^d \omega_d$ by volume subadditivity, i.e.\ $M_{\mathrm{iso}} \ge (R_\parallel/\delta_\parallel)^d$. For~\textup{(2)}, the non-transfer statements follow from Proposition~\ref{prop:ch10-memorization-nontransfer}\textup{(1)}. Parts~\textup{(3)}--\textup{(4)} (with $\mathcal{E}_{\mathrm{conf}}(u) = \varepsilon\|\mathcal{Q}_r u\|^2$ on non-trivial shells $1 \le r < R$, $R \ge 2$) and~\textup{(5)}--\textup{(6)} assemble Theorems~\ref{thm:10-4-dag}\textup{(3)} and~\ref{thm:10-5-bundling}\textup{(3)}, the random-label Gibbs lock $\ge \log C$, Theorem~\ref{thm:ch18-dlap-coherence-law}, and Proposition~\ref{prop:ch10-memorization-nontransfer}\textup{(2)--(3)} directly.

For Proposition~\ref{prop:ch17-parity-witness}\textup{(1)}--\textup{(2)}, every vertex $x \in \{\pm 1\}^d$ has degree $d$, and flipping coordinate $j$ multiplies $y_{S^*}(x) = \prod_{i \in S^*} x_i$ by $-1$ if $j \in S^*$ and $+1$ if $j \notin S^*$. Thus $(A_{\mathrm{cube}} y_{S^*})(x) = (d - 2|S^*|)y_{S^*}(x)$ and $(L_{\mathrm{sym}} y_{S^*})(x) = \frac{2 k_{\mathrm{par}}}{d} y_{S^*}(x)$. Since $\lambda_1(L_{\mathrm{sym}}) = 2/d$ ($|S^*| = 1$) and $\lambda_{\max}(L_{\mathrm{sym}}) = 2$ ($S^* = [d]$), we obtain $D_{\mathrm{Lap}}(y_{S^*}) = k_{\mathrm{par}}/d$, with $\mathbb{E}_\pi[y_{S^*}] = 0$ for every $k_{\mathrm{par}} \ge 1$ and $E_{\mathrm{coh}} = 0$ at $k_{\mathrm{par}} = d$. For any $k_{\mathrm{par}} \ge 2$ and $j \in [d]$, $S^* \triangle \{j\}$ is nonempty, so $\mathbb{E}_\pi[y_{S^*} x_j] = \mathbb{E}_\pi[\prod_{i \in S^* \triangle \{j\}} x_i] = 0$. Since $\mathbb{P}(y_{S^*} = \pm 1) = 1/2$, this gives $\mathbb{E}[x_j \mid y_{S^*} = +1] = \mathbb{E}[x_j \mid y_{S^*} = -1] = 0$ for all $j \in [d]$ and hence $X_{\mathrm{val}}(\pi) = 0$ identically. By contrast, $y_{\{1\}}(x) = x_1$ satisfies $\mathbb{E}[x \mid y = \pm 1] = \pm e_1$ and $\sigma_{\min}(X_{\mathrm{val}}(\pi)) = 1$. \hfill$\blacksquare$

%% file: chapters/appendix_a_proofs/s04_proofs_parts4_5.tex
\subsection{Proofs for Book~II: Scale-Native Analysis (Chapters~\ref{sec:contagion-infinity}--\ref{sec:part5-scale-native-positioning})}

\subsubsection{Chapter~\ref{sec:contagion-infinity}: Cochain Calculus and Carry--Holonomy Duality}

\paragraph{Proof of Theorem~\ref{thm:part5-carry-cochain-algebra}.}
\textup{(1)}~By bilinearity of $\otimes_R$ over a commutative ring $R$, associativity reads
\begin{align*}
  \bigl((a, A) \star (b, B)\bigr) \star (c, C)
  &\;=\; \bigl(a + b + c,\; A + B + C + a \otimes b + (a + b) \otimes c\bigr) \\
  &\;=\; \bigl(a + b + c,\; A + B + C + a \otimes (b + c) + b \otimes c\bigr) \\
  &\;=\; (a, A) \star \bigl((b, B) \star (c, C)\bigr).
\end{align*}
Clearly $(0, 0) \star (a, A) = (a, A) = (a, A) \star (0, 0)$, and $(a, A) \star (-a, -A + a \otimes a) = (0, a \otimes a - a \otimes a) = (0, 0) = (-a, -A + a \otimes a) \star (a, A)$. For the iterated product, we induct on $K \ge 1$. At $K = 1$, both sums over $2 \le j \le 1$ and $1 \le i < j \le 1$ are empty, yielding $(g_1, 0)$. Assuming the claim at $K - 1$, multiplying on the right by $(g_K, 0)$ adds $\bigl(\sum_{i=1}^{K-1} g_i\bigr) \otimes g_K = \allowbreak g(0, K-1) \otimes g(K-1, K) = \allowbreak (g \smile g)(0, K-1, K) = \allowbreak \sum_{i=1}^{K-1} g_i \otimes g_K$ to the second slot, completing the induction. Notice also the shifted $0$-cochain Leibniz identity $\delta(fg)(x_0, x_1) = \allowbreak (f(x_1) - f(x_0))g(x_0) + f(x_1)(g(x_1) - g(x_0)) = \allowbreak (\delta f)g(x_0) + f(x_0)(\delta g) + (\delta f)(\delta g)$ by direct expansion.

\textup{(2)}~$\pi_{\mathrm{ab}}((a, A) \star (b, B)) = a + b = \pi_{\mathrm{ab}}(a, A) + \pi_{\mathrm{ab}}(b, B)$ is a group homomorphism, surjective via $\pi_{\mathrm{ab}}(a, 0) = a$, with injective inclusion $\iota(C) = (0, C)$ satisfying $\iota(C_1) \star \iota(C_2) = (0, C_1 + C_2) = \iota(C_1 + C_2)$ and $\im\iota = \{0\} \times (M \otimes_R M) = \ker\pi_{\mathrm{ab}}$. Centrality follows from
\[
  (a, A) \star (0, C) \star (a, A)^{-1}
  \;=\; (a, A + C) \star (-a, -A + a \otimes a)
  \;=\; (0, C).
\]
Computing the conjugate directly gives
\begin{align*}
  (a, A) \star (b, B) \star (a, A)^{-1}
  &\;=\; (a + b,\, A + B + a \otimes b) \star (-a,\, -A + a \otimes a) \\
  &\;=\; \bigl(b,\, B + a \otimes b + a \otimes a - (a + b) \otimes a\bigr)
   \;=\; (b,\, B + a \otimes b - b \otimes a),
\end{align*}
and multiplying on the right by $(b, B)^{-1} = (-b, -B + b \otimes b)$ yields $(0,\, a \otimes b - b \otimes a)$. When $M = R^d$ with $R \neq 0$ and $d \ge 1$, $(0, e_1 \otimes e_1) \neq (0, 0)$ shares $\pi_{\mathrm{ab}}$-image $0$ with $(0, 0)$, ruling out any left inverse $\Phi : M \to T^{(2)}(M)$. When $d \ge 2$, any group-homomorphism section $s : M \to T^{(2)}(M)$ with $\pi_{\mathrm{ab}} \circ s = \mathrm{id}_M$ would satisfy $s(e_1) \star s(e_2) = s(e_1 + e_2) = s(e_2 + e_1) = s(e_2) \star s(e_1)$, forcing $[(s(e_1)), (s(e_2))]_\star = (0, e_1 \otimes e_2 - e_2 \otimes e_1) = (0, 0)$, impossible since $1 \neq 0$ in $R$.

\textup{(3)}~Over any linear ordered field $\mathbb{F}$, $1 + 1 > 0$ implies $2 \neq 0$ is invertible. Under $M \otimes_{\mathbb{F}} M \cong \mathbb{F}^{d \times d}$ ($a \otimes b \leftrightarrow a b^\top$, $\tau(X) = X^\top$), every $X \in \mathbb{F}^{d \times d}$ decomposes as $X = \Sym(X) + \Skew(X)$. For any $S \in \Sym(\mathbb{F}^{d \times d})$ and $K \in \Skew(\mathbb{F}^{d \times d})$, $\tr(S^\top K) = \tr(SK) = \tr((SK)^\top) = \tr(K^\top S^\top) = -\tr(KS) = -\tr(SK)$, so $2\tr(SK) = 0$ and hence $\langle S, K\rangle_F = \tr(S^\top K) = 0$. Parallel addition yields $\mathbf{j}_2(+\delta) + \mathbf{j}_2(-\delta) = (0, \frac{1}{2}\delta\delta^\top + \frac{1}{2}\delta\delta^\top) = (0, \delta\delta^\top)$. Every commutator $(0, a b^\top - b a^\top)$ lies in $\{0\} \times \Skew(\mathbb{F}^{d \times d})$, and conversely every basis skew term $c(E_{ij} - E_{ji}) = (c e_i) e_j^\top - e_j (c e_i)^\top$ equals $[(c e_i, 0), (e_j, 0)]_\star$ while central elements multiply additively, so $[T^{(2)}(\mathbb{F}^d), T^{(2)}(\mathbb{F}^d)]_\star = \{0\} \times \Skew(\mathbb{F}^{d \times d})$. For $d \ge 1$, $(0, I_d)$ lies in $\ker\pi_{\mathrm{ab}} \setminus (\{0\} \times \Skew(\mathbb{F}^{d \times d}))$. \hfill$\blacksquare$

\paragraph{Proof of Proposition~\ref{thm:part5-forgetful-projection-noncomm}.}
\textup{(1)}~This is the $M = \mathbb{R}^P$ specialization of Theorem~\ref{thm:part5-carry-cochain-algebra}\textup{(2)--(3)}.

\textup{(2)}~On $T^{(2)}(\mathbb{R}^P)$, note first that $\mathcal{R}_{\mathrm{birth}}(\tilde{\pi}_{\mathrm{GF}}(S, C)) = (S, 0) = \tilde{\pi}_{\mathrm{GF}}(S, C)$ identically. At $x = (0, \mathbf{1}\mathbf{1}^\top)$ ($P \ge 1$), $\mathcal{R}_{\mathrm{birth}}(\tilde{\pi}_{\mathrm{GF}}(x)) = (0, 0) \in \Sigma_{\mathrm{alg}}$ whereas $\tilde{\pi}_{\mathrm{GF}}(\mathcal{R}_{\mathrm{birth}}(x))$ has first slot $P\,\mathbf{1} \neq 0$ and exits $\Sigma_{\mathrm{alg}}$; for $P \ge 2$, the two-step commutator $[(e_1, 0), (e_2, 0)]_\star = (0, E_{12} - E_{21})$ likewise remains in $\Sigma_{\mathrm{alg}}$ under $\mathcal{R}_{\mathrm{birth}} \circ \tilde{\pi}_{\mathrm{GF}}$ yet exits in coordinate~$1$ ($1 \neq 0$) under $\tilde{\pi}_{\mathrm{GF}} \circ \mathcal{R}_{\mathrm{birth}}$.

For any quadratic step family $\mathcal{U}_\eta(\theta) = \theta + \eta F_1(\theta) + \eta^2 F_2(\theta)$ ($\eta > 0$), the algebraic $\bmod\,\eta^2$ ring projection $\mathcal{P}_{\mathrm{lim}}$ sends $(F_1, F_2) \mapsto (F_1, 0)$, giving $\mathcal{P}_{\mathrm{lim}}(\mathcal{U})_\eta(\theta) = \theta + \eta F_1(\theta)$ with zero limit operator:
\begin{itemize}[leftmargin=1.8em,itemsep=1pt]
  \item \emph{Regular-point agreement:} Let $W \subseteq \mathbb{R}^P$ be a linear subspace with $\theta_0 \in W$ and $F_1(\theta_0) \notin W$. For every $\eta > 0$, $\mathcal{P}_{\mathrm{lim}}(\mathcal{U})_\eta(\theta_0) = \theta_0 + \eta F_1(\theta_0) \notin W$ (else $\eta^{-1}((\theta_0 + \eta F_1(\theta_0)) - \theta_0) = F_1(\theta_0) \in W$), so $\mathcal{R}_W(\mathcal{P}_{\mathrm{lim}}(\mathcal{U}))(\theta_0)_\eta = 1$. If $F_2(\theta_0) \in W$, then $F_1(\theta_0) + \eta F_2(\theta_0) \notin W$ for every $\eta > 0$, so $\mathcal{R}_W(\mathcal{U})(\theta_0)_\eta = 1$ for all $\eta > 0$. Otherwise, if some $\eta_1 > 0$ satisfies $F_1(\theta_0) + \eta_1 F_2(\theta_0) \in W$, then no $\eta \in (0, \eta_1)$ can also satisfy $F_1(\theta_0) + \eta F_2(\theta_0) \in W$ (subtracting and dividing by $\eta_1 - \eta \neq 0$ would force $F_2(\theta_0) \in W$ and hence $F_1(\theta_0) \in W$); setting $\eta_0 := \eta_1$ (or $\eta_0 := 1$ if no such $\eta_1$ exists) yields $\mathcal{R}_W(\mathcal{U})(\theta_0)_\eta = 1 = \mathcal{R}_W(\mathcal{P}_{\mathrm{lim}}(\mathcal{U}))(\theta_0)_\eta$ for all $\eta \in (0, \eta_0)$.
  \item \emph{Singular discrepancy:} Fix $\theta_0 \in \Sigma$ (so $F_1(\theta_0) = 0$) and finite $\eta > 0$ with $\theta_0 + \eta^2 F_2(\theta_0) \notin \Sigma$. Under $\mathcal{P}_{\mathrm{lim}}$, $\mathcal{P}_{\mathrm{lim}}(\mathcal{U})_\eta(\theta_0) = \theta_0 + \eta F_1(\theta_0) = \theta_0 \in \Sigma$, so $\mathcal{R}_\Sigma(\mathcal{P}_{\mathrm{lim}}(\mathcal{U}))(\theta_0)_\eta = 0$ and $\eta^{-2}(\mathcal{P}_{\mathrm{lim}}(\mathcal{U})_\eta(\theta_0) - \theta_0) = 0$. Under the unprojected family $\mathcal{U}_\eta$, $\mathcal{U}_\eta(\theta_0) = \theta_0 + \eta^2 F_2(\theta_0) \notin \Sigma$, so $\mathcal{R}_\Sigma(\mathcal{U})(\theta_0)_\eta = 1 \neq 0$ and $\eta^{-2}(\mathcal{U}_\eta(\theta_0) - \theta_0) = F_2(\theta_0) \neq 0$.
\end{itemize}
For an $F_1$-invariant linear subspace $W \subset \mathbb{R}^P$ ($F_1(W) \subseteq W$) and $\theta_0 \in W$ with $P_{W^\perp} F_2(\theta_0) \neq 0$, the exact same argument applies with $W$ in place of $\Sigma$: $\mathcal{P}_{\mathrm{lim}}(\mathcal{U})_\eta(\theta_0) = \theta_0 + \eta F_1(\theta_0) \in W$ for all $\eta > 0$, whereas $P_{W^\perp}\mathcal{U}_\eta(\theta_0) = \eta^2 P_{W^\perp} F_2(\theta_0) \neq 0$ for every $\eta > 0$ (in Example~\ref{ex:part5-holonomy-limit-erasure}, $T_{21}(\eta)\theta = \theta - 2\eta S\theta + \eta^2 A_2 A_1\theta$ leaves $W = \mathrm{span}\{e_1\}$ invariant under $F_1(\theta) = -2 S\theta$, while $e_2^\top F_2(e_1) = e_2^\top A_2 A_1 e_1 = 1 \neq 0$). \hfill$\blacksquare$

\paragraph{Proof of Proposition~\ref{thm:5-3-levy} and Theorem~\ref{thm:part5-chen-holonomy-duality}.}
For Proposition~\ref{thm:5-3-levy}, $S S^\top = C(g) + C(g)^\top + \sum_i g_i g_i^\top$ gives $\Sym(C(g)) = \frac{1}{2}(S S^\top - \sum_i g_i g_i^\top)$ ($S_m$-invariant on unordered $\{g_i\}$); reversal $i \mapsto m+1-i$ flips $i < j$ to $j' < i'$, giving $C(\mathrm{rev}\,g) = C(g)^\top$, $A_{\mathrm{Levy}}(\mathrm{rev}\,g) = \Skew(C(g)^\top) = -A_{\mathrm{Levy}}(g)$, and $\frac{1}{2}(A_{\mathrm{Levy}}(g) + A_{\mathrm{Levy}}(\mathrm{rev}\,g)) = 0$; swapping $(u, v)$ shifts $A_{\mathrm{Levy}}$ by $\Skew(vu^\top) - \Skew(uv^\top) = -2\,\Skew(uv^\top)$.

For Theorem~\ref{thm:part5-chen-holonomy-duality}, write $\Delta\theta_{j-1} := \theta_{j-1} - \theta_0 = \sum_{i=1}^{j-1}\sum_{a=1}^M \xi_{i,a} V_a(\theta_{i-1})$ (with $\Delta\theta_0 = 0$). Inserting the exact identity $V_b(\theta_{j-1}) = V_b(\theta_0) + J_b(\theta_0)\Delta\theta_{j-1} + \delta^2 V_b(\theta_0; \Delta\theta_{j-1})$ into the telescoping sum $\theta_K(\xi) - \theta_0 = \sum_{j=1}^K \sum_{b=1}^M \xi_{j,b} V_b(\theta_{j-1})$ and splitting $V_a(\theta_{i-1}) = V_a(\theta_0) + \bigl(V_a(\theta_{i-1}) - V_a(\theta_0)\bigr)$ inside $\Delta\theta_{j-1}$ gives
\[
  \theta_K(\xi) - \theta_0
  \;=\; \sum_{a=1}^M \Bigl(\sum_{j=1}^K \xi_{j,a}\Bigr) V_a(\theta_0)
   + \sum_{a,b=1}^M \Bigl(\sum_{1 \le i < j \le K} \xi_{i,a}\xi_{j,b}\Bigr) J_b(\theta_0) V_a(\theta_0)
   + R_{\ge 3}(\xi; \theta_0),
\]
with exact closed-form remainder
\[
  R_{\ge 3}(\xi; \theta_0)
  \;:=\; \sum_{j=1}^K \sum_{b=1}^M \xi_{j,b}\,\delta^2 V_b(\theta_0; \Delta\theta_{j-1})
   + \sum_{1 \le i < j \le K} \sum_{a,b=1}^M \xi_{i,a}\xi_{j,b}\,J_b(\theta_0)\bigl(V_a(\theta_{i-1}) - V_a(\theta_0)\bigr).
\]
By Definition~\ref{def:discrete-levy-area}, $\sum_{j=1}^K \xi_{j,a} = S(\xi)_a$ and $\sum_{1 \le i < j \le K} \xi_{i,a}\xi_{j,b} = C(\xi)_{ab} = \Sym(C(\xi))_{ab} + A_{\mathrm{Levy}}(\xi)_{ab}$. Using symmetry $\Sym(C(\xi))_{ba} = \Sym(C(\xi))_{ab}$ and exchanging dummy indices $a \leftrightarrow b$ yields
\[
  \sum_{a,b=1}^M \Sym\bigl(C(\xi)\bigr)_{ab}\,J_b V_a(\theta_0)
  \;=\; \frac{1}{2}\sum_{a,b=1}^M \Sym\bigl(C(\xi)\bigr)_{ab}\,\bigl(J_b V_a + J_a V_b\bigr)(\theta_0).
\]
Using antisymmetry $A_{\mathrm{Levy}}(\xi)_{ba} = -A_{\mathrm{Levy}}(\xi)_{ab}$ and $A_{\mathrm{Levy}}(\xi)_{aa} = 0$ yields
\[
  \begin{aligned}
    \sum_{a,b=1}^M A_{\mathrm{Levy}}(\xi)_{ab}\,J_b V_a(\theta_0)
    &\;=\; \sum_{1 \le a < b \le M} A_{\mathrm{Levy}}(\xi)_{ab}\,\bigl(J_b(\theta_0) V_a(\theta_0) - J_a(\theta_0) V_b(\theta_0)\bigr) \\
    &\;=\; \sum_{1 \le a < b \le M} A_{\mathrm{Levy}}(\xi)_{ab}\,[V_a, V_b]_{\mathrm{J}}(\theta_0),
  \end{aligned}
\]
establishing~\eqref{eq:part5-chen-holonomy}. For~(1), Proposition~\ref{thm:5-3-levy}\textup{(1)--(2)} gives $S(\mathrm{rev}\,\xi) = S(\xi)$, $\Sym(C(\mathrm{rev}\,\xi)) = \Sym(C(\xi))$, and $A_{\mathrm{Levy}}(\mathrm{rev}\,\xi) = -A_{\mathrm{Levy}}(\xi)$, so subtracting~\eqref{eq:part5-chen-holonomy} at $\mathrm{rev}\,\xi$ from $\xi$ cancels the first two sums identically and doubles the skew sum. When $V_a(\theta) = A_a\theta$ with $J_b = A_b$, $\delta^2 V_b \equiv 0$ leaves only the second sum in $R_{\ge 3}(\xi; \theta_0)$; for $K \le 2$, the only index pair with $i < j$ has $i = 1$, where $\theta_{i-1} = \theta_0$ so $V_a(\theta_{i-1}) - V_a(\theta_0) = 0$ and $R_{\ge 3} \equiv 0$ identically (while for $K \ge 3$, $\theta_{i-1} - \theta_0 = O(\|\xi\|)$ makes each summand $O(\|\xi\|^3)$), and $[V_a, V_b]_{\mathrm{J}}(\theta_0) = (A_b A_a - A_a A_b)\theta_0 = [A_b, A_a]\theta_0$. For~(2), if $[V_a, V_b]_{\mathrm{J}}(\theta_0) = 0$ for all $a < b$, every term vanishes; if $K = 1$, the index set $1 \le i < j \le 1$ is empty so $C(\xi) = 0$ and $A_{\mathrm{Levy}}(\xi) = 0$; if $\xi_j = w_j \mathbf{1}_M$, then $\xi_i \xi_j^\top = w_i w_j \mathbf{1}_M \mathbf{1}_M^\top$ is symmetric for all $i < j$, so $A_{\mathrm{Levy}}(\xi) = \Skew(C(\xi)) = 0$. Finally, for the epoch partition $[N] = \bigsqcup_{j=1}^K \mathcal{B}_{e,j}$ with $V_a(\theta) = -\frac{1}{N}\tilde{g}_{\mathrm{blk},a}(\theta)$ and $\xi_{j,a} = \eta_{\mathrm{blk}}^{\mathrm{ep}}\mathbf{1}_{a \in \mathcal{B}_{e,j}}$, disjointness gives $S(\xi)_a = \eta_{\mathrm{blk}}^{\mathrm{ep}}$ (so $\sum_a S(\xi)_a V_a(\theta_e) = -\eta_{\mathrm{blk}}^{\mathrm{ep}}\bar{g}_{\mathrm{blk}}(\theta_e)$) and $C(\xi)_{ab} = (\eta_{\mathrm{blk}}^{\mathrm{ep}})^2 \mathbf{1}_{i < j}$ for $a \in \mathcal{B}_{e,i}$ and $b \in \mathcal{B}_{e,j}$, hence $A_{\mathrm{Levy}}(\xi)_{ab} = \frac{1}{2}(\eta_{\mathrm{blk}}^{\mathrm{ep}})^2 \operatorname{sgn}(j - i)$, matching $\mathcal{R}_{\mathrm{comm},\mathrm{blk}}(\theta_e)$ in~\eqref{eq:epoch-macro-step} term-for-term. \hfill$\blacksquare$

\paragraph{Proof of Propositions~\ref{thm:5-4-kink} and~\ref{thm:3-6-separation} and Corollary~\ref{cor:part5-compositional-taylor-collapse}.}
For Proposition~\ref{thm:5-4-kink} (canonical $\JMk{3}$ zero-radius kink witness $\phi_+$), $z_0 < 0 < z_1$ gives $\phi_+(z_1) - \phi_+(z_0) = z_1 < z_1 - z_0$, so $S_{\phi_+}(z_0, z_1) = z_1/(z_1-z_0) \in (0, 1)$, and checking the sign cases of $(z, |z|-\delta)$ yields $\Delta^2_\delta\phi_+(z) = \max(\delta - |z|, 0)$ ($> 0 \iff |z| < \delta$).

For Proposition~\ref{thm:3-6-separation}: in~\textup{(1)} (canonical $\JMk{3}$ unit-kink witness $\phi_+$), $r := \min(\delta, \frac{1}{4(M+1)}) > 0$ gives $|\phi_+(\pm r) - a(\pm r)| \ge \frac{1}{2}r > Mr^2$ (taking $+r$ if $a \le \frac{1}{2}$, else $-r$); in~\textup{(2)}, the single-link cap $\alpha r^2 - Mr^3 > 0 \implies r < \alpha/M$ yields $T \ge \Delta/(\alpha r^2) > \Delta M^2/\alpha^3$; in~\textup{(3)}, for the $d$-link cascade in the high-curvature regime $M R_{\mathrm{ref}} > \alpha$ (where $(M R_{\mathrm{ref}}/\alpha)^{2d} > 1$ for $d \ge 1$), induction from $r_{k+1} \le (\alpha/(M R_{\mathrm{ref}})) r_k$ (or the cumulative contraction hypothesis directly) gives $0 < r_d \le (\alpha/(M R_{\mathrm{ref}}))^d r_0$ for $r_0, r_d > 0$, whence $T_d \ge \Delta/(\alpha r_d^2) \ge \frac{\Delta}{\alpha r_0^2}(M R_{\mathrm{ref}}/\alpha)^{2d}$; and in~\textup{(4)}, $M = 0$ removes all radius caps.

For Corollary~\ref{cor:part5-compositional-taylor-collapse}, observe first that $G_\ell$-Lipschitzness of a $C^1$ map $f_\ell$ implies $\|Df_\ell(y)\|_{\mathrm{op}} \le G_\ell$ everywhere. Define $\widetilde{K}_\ell := \sum_{j=1}^\ell (\prod_{s=j+1}^\ell G_s) K_j \Lambda_{j-1}^2$. We prove by induction on $\ell \in \{1, \dots, L\}$ that $\Phi_\ell = f_\ell \circ \cdots \circ f_1$ is $\Lambda_\ell$-Lipschitz and satisfies $\|\Phi_\ell(x + u) - \Phi_\ell(x) - D\Phi_\ell(x) u\|_2 \le \widetilde{K}_\ell \|u\|_2^2$ for all $x, u \in \mathbb{R}^{m_0}$. At $\ell = 1$, $\Lambda_1 = G_1$ and $\widetilde{K}_1 = K_1$, matching the layer hypotheses. Assuming the claim at $\ell - 1$, set $y := \Phi_{\ell-1}(x)$, $\Delta y := \Phi_{\ell-1}(x + u) - \Phi_{\ell-1}(x)$, and $d y := D\Phi_{\ell-1}(x) u$. Then $\|\Phi_\ell(x + u) - \Phi_\ell(x)\|_2 = \|f_\ell(y + \Delta y) - f_\ell(y)\|_2 \le G_\ell \|\Delta y\|_2 \le G_\ell \Lambda_{\ell-1}\|u\|_2 = \Lambda_\ell \|u\|_2$. Moreover, by the chain rule $D\Phi_\ell(x) u = Df_\ell(y)\,d y$,
\[
  \Phi_\ell(x + u) - \Phi_\ell(x) - D\Phi_\ell(x) u
  \;=\; \bigl[f_\ell(y + \Delta y) - f_\ell(y) - Df_\ell(y)\,\Delta y\bigr]
   + Df_\ell(y)\,(\Delta y - d y),
\]
so the triangle inequality and induction hypothesis yield
\begin{align*}
  \|\Phi_\ell(x + u) - \Phi_\ell(x) - D\Phi_\ell(x) u\|_2
  &\;\le\; K_\ell \|\Delta y\|_2^2 + \|Df_\ell(y)\|_{\mathrm{op}}\,\|\Delta y - d y\|_2 \\
  &\;\le\; \bigl(K_\ell \Lambda_{\ell-1}^2 + G_\ell \widetilde{K}_{\ell-1}\bigr)\,\|u\|_2^2
   \;=\; \widetilde{K}_\ell\,\|u\|_2^2,
\end{align*}
completing the induction since $G_\ell \sum_{j=1}^{\ell-1}(\prod_{s=j+1}^{\ell-1} G_s) K_j \Lambda_{j-1}^2 + K_\ell \Lambda_{\ell-1}^2 = \widetilde{K}_\ell$. For~(1), if $G_\ell \ge G > 1$ and $K_\ell \ge K > 0$ for all $\ell \in [L]$, then every term satisfies $(\prod_{s=j+1}^L G_s) K_j \Lambda_{j-1}^2 \ge K G^{L - j} G^{2(j - 1)} = K G^{L + j - 2}$, so
\[
  \widetilde{K}_L
  \;\ge\; K G^{L - 1}\sum_{j=1}^L G^{j - 1}
  \;=\; K G^{L - 1}\,\frac{G^L - 1}{G - 1}
  \;\ge\; K G^{2(L - 1)}
\]
(retaining the $j = L$ summand). Applying Proposition~\ref{thm:3-6-separation}\textup{(2)} with $M = \widetilde{K}_L$ gives $r_L < \alpha / \widetilde{K}_L \le \alpha / (K G^{2(L-1)})$ and $T_L \ge \Delta / (\alpha r_L^2) > \Delta \widetilde{K}_L^2 / \alpha^3 \ge (\Delta K^2 / \alpha^3) G^{4(L-1)}$. At $G = 1$, $\widetilde{K}_L \ge \sum_{j=1}^L K = L K$ yields $T_L > \Delta L^2 K^2 / \alpha^3$. For~(2), Theorems~\ref{thm:2-1} and~\ref{thm:2-2} yield exact ex-post two-point chord secants $S_{\Phi_L}(\theta_{t+1}, \theta_t)$ with zero remainder ($M \equiv 0$) across arbitrary depth $L$ and finite step radius $r_0 > 0$, even across piecewise-affine $\JMk{3}$ kinks. For any $L_\sigma$-Lipschitz activation and finite $h > 0$, the triangle inequality gives
\[
  |\bar{S}_{\mathrm{sym},\sigma,h}(z_2) - \bar{S}_{\mathrm{sym},\sigma,h}(z_1)|
  \;\le\; \frac{|\sigma(z_2 + h) - \sigma(z_1 + h)| + |\sigma(z_2 - h) - \sigma(z_1 - h)|}{2h}
  \;\le\; \frac{L_\sigma}{h}\,|z_2 - z_1|,
\]
establishing $L_{\bar{S}} = L_\sigma / h$. Conversely, for an ex-ante step $\theta_{t+1} = \theta_t - \eta g_t$ using a fixed backward operator $J_{\mathrm{back}}(\theta_t) = J_L \cdots J_1$ alongside the factored secant $S_{\Phi_L}(\theta_{t+1}, \theta_t) = S_{f_L} \cdots S_{f_1}$, adding and subtracting $J_{\mathrm{back}}(\theta_t)(-\eta g_t)$ and telescoping gives
\[
  S_{\Phi_L}(\theta_{t+1}, \theta_t) - J_{\mathrm{back}}(\theta_t)
  \;=\; \sum_{\ell=1}^L \bigl(S_{f_L}\cdots S_{f_{\ell+1}}\bigr)\bigl(S_{f_\ell} - J_\ell\bigr)\bigl(J_{\ell-1}\cdots J_1\bigr),
\]
so under $\|S_{f_s}\|_{\mathrm{op}} \le G_s$ each layer's secant-to-backward discrepancy $(S_{f_\ell} - J_\ell)$ enters $r_t$ bounded in operator norm by the downstream product $\Lambda_{\ell+1:L} = \prod_{s=\ell+1}^L G_s$. \hfill$\blacksquare$

\subsubsection{Chapter~\ref{sec:finite-operating-windows}: Finite Operating Polytopes}

\paragraph{Proof of Theorem~\ref{thm:5-1-contagion}, Corollary~\ref{cor:dyadic-witness}, Remark~\ref{rem:matrix-kernel-cut-cone}, Theorem~\ref{thm:part5-operating-window-triangle}, and Corollary~\ref{cor:part5-width-depth-separation}.}
For Theorem~\ref{thm:5-1-contagion}(1), induction over $k$ composes $g_s s_s - \beta_s \le s_{s+1}$ ($g_s > 0$) to $G_\gamma s_0 - C \le s_k$ ($G_\gamma = \prod_s g_s > 0$), and $|a_s u_s| = |(a_s u_s + b_s u_{s+1}) - b_s u_{s+1}| \le B_s + |b_s||u_{s+1}|$ gives $|u_k| \ge A|u_0| - C$ ($A = \prod_s |a_s/b_s| > 0$). For~(2), $s \ge s - \beta_\gamma \implies \beta_\gamma \ge 0$; $s \ge G_\gamma s - \beta_\gamma$ ($G_\gamma > 1$) $\implies s \le \beta_\gamma/(G_\gamma - 1)$; $-s \ge G_\gamma s - \beta_\gamma$ ($G_\gamma > 0$) $\implies s \le \beta_\gamma/(1 + G_\gamma)$; and $|(a_1 b_2 - a_2 b_1)u| = |b_2(a_1 u + b_1 v) - b_1(a_2 u + b_2 v)| \le |b_2|B_1 + |b_1|B_2$. For~(3), $a=0$ frees $u_{\mathrm{inf}}$ at $u_{\mathrm{core}} = 0$ (or $|b|K \le B$) while $a \neq 0$ caps $|u_{\mathrm{inf}}| \le (B+|b|K)/|a|$. For Corollary~\ref{cor:dyadic-witness}, $0 < 2\,\mathrm{lo} < \mathrm{hi}$ places $2^p \in (\mathrm{lo}, \mathrm{hi})$ at $p = \lfloor \log_2 \mathrm{lo} \rfloor + 1$ ($2^{p-1} \le \mathrm{lo} < 2^p \le 2\,\mathrm{lo} < \mathrm{hi}$). For Remark~\ref{rem:matrix-kernel-cut-cone}, given $|A u_0| \le B$ and $C u_0 \le D$: if $d \in \ker A \cap \{C v \le 0\}$, then $|A(u_0 + t d)| = |A u_0| \le B$ and $C(u_0 + t d) = C u_0 + t C d \le D$ for all $t \ge 0$; conversely, if some row satisfies $a_i^\top d \neq 0$, then $|a_i^\top(u_0 + t d)| \ge t|a_i^\top d| - |a_i^\top u_0| > B_i$ for $t > (B_i + |a_i^\top u_0|)/|a_i^\top d|$, and if some row satisfies $c_j^\top d > 0$, then $c_j^\top(u_0 + t d) > D_j$ for $t > (D_j - c_j^\top u_0)/(c_j^\top d)$, so $\mathrm{rec}(P) = \ker A \cap \{C v \le 0\}$. Writing $P = \{u : M u \le b\}$ with $M = (A^\top, -A^\top, C^\top)^\top$, homogeneous Farkas duality states that $\{d : M d \le 0,\; c^\top d > 0\} = \emptyset$ iff $c \in M^\top \mathbb{R}_{\ge 0}^{2m+p}$; applying this to $c = \pm e_i$ (for nonempty $P$) yields $\mathrm{rec}(P) = \{0\} \iff \pm e_i \in M^\top \mathbb{R}_{\ge 0}^{2m+p}$ for all $i \in [n]$, while inhomogeneous Farkas duality gives $P = \emptyset \iff \exists y \ge 0$ with $M^\top y = 0$ and $b^\top y < 0$.

For Theorem~\ref{thm:part5-operating-window-triangle}, set $s_1 := \log(1/\eta)$ and $s_2 := \log T$. Taking logarithms in~(i) gives $2 s_1 - (-\log c_{\mathrm{birth}}) \le s_2$ ($g_1 = 2$, $\beta_1 = -\log c_{\mathrm{birth}}$); taking logarithms in~(ii) gives $1 \cdot s_2 - \log(M_{\mathrm{mem}}/\varepsilon_{\mathrm{priv}}) \le s_1$ ($g_2 = 1$, $\beta_2 = \log(M_{\mathrm{mem}}/\varepsilon_{\mathrm{priv}})$). Composing these two edges gives $G_\gamma s_1 - \beta_\gamma \le s_1$ with $G_\gamma = g_1 g_2 = 2 > 1$ and $\beta_\gamma = g_2\beta_1 + \beta_2 = \log\bigl(M_{\mathrm{mem}}/(c_{\mathrm{birth}}\varepsilon_{\mathrm{priv}})\bigr)$. By Theorem~\ref{thm:5-1-contagion}\textup{(2)}, $s_1 \le \beta_\gamma/(2 - 1) = \log(1/\eta_{\min})$, so $\eta \ge \eta_{\min} := c_{\mathrm{birth}}\varepsilon_{\mathrm{priv}}/M_{\mathrm{mem}} > 0$. Combining with~(iii) yields $\eta \in [\eta_{\min}, 2/\lambda_{\max}]$; substituting $\eta \le 2/\lambda_{\max}$ into~(i) gives $T \ge c_{\mathrm{birth}}/\eta^2 \ge \lambda_{\max}^2 c_{\mathrm{birth}}/4 = T_{\min}$, and substituting $\eta \ge \eta_{\min}$ into~(ii) gives $T \le M_{\mathrm{mem}}/(\varepsilon_{\mathrm{priv}}\eta) \le M_{\mathrm{mem}}^2/(\varepsilon_{\mathrm{priv}}^2 c_{\mathrm{birth}}) = T_{\max}$. In $(u_\eta, u_T) = (\log\eta, \log T)$ coordinates, $M = \bigl(\begin{smallmatrix}-2&-1\\1&1\\1&0\end{smallmatrix}\bigr)$ satisfies $(1,1,0)M = -e_1^\top$, $(0,0,1)M = e_1^\top$, $(1,0,2)M = -e_2^\top$, $(1,2,0)M = e_2^\top$, and $(1,1,1)M = 0$ with $b^\top(1,1,1) = \log\bigl(2M_{\mathrm{mem}}/(\lambda_{\max}c_{\mathrm{birth}}\varepsilon_{\mathrm{priv}})\bigr)$. The three half-planes intersect in a closed, bounded triangle with vertices $(\log\eta_{\min}, \log T_{\max})$, $(\log(2/\lambda_{\max}), \log T_{\min})$, and $\bigl(\log(2/\lambda_{\max}), \log(\lambda_{\max} M_{\mathrm{mem}}/(2\varepsilon_{\mathrm{priv}}))\bigr)$ whenever $\eta_{\min} \le 2/\lambda_{\max}$, proving~(1). For~(2), $\varepsilon_{\mathrm{priv}} > 2 M_{\mathrm{mem}}/(\lambda_{\max} c_{\mathrm{birth}})$ is equivalent to $\eta_{\min} > 2/\lambda_{\max}$ (equivalently $b^\top(1,1,1) < 0$), making $[\eta_{\min}, 2/\lambda_{\max}] = \emptyset$. For~(3), $\varepsilon_{\mathrm{priv}} < M_{\mathrm{mem}}/(\lambda_{\max} c_{\mathrm{birth}})$ is equivalent to $0 < 2\eta_{\min} < 2/\lambda_{\max}$, so Corollary~\ref{cor:dyadic-witness} yields $p \in \mathbb{Z}$ with $\eta = 2^p \in (\eta_{\min}, 2/\lambda_{\max})$; at this $\eta$, the upper-to-lower horizon ratio $\frac{M_{\mathrm{mem}}/(\varepsilon_{\mathrm{priv}}\eta)}{c_{\mathrm{birth}}/\eta^2} = \frac{\eta}{\eta_{\min}} > 1$ ensures a non-degenerate feasible interval for $T$.

For Corollary~\ref{cor:part5-width-depth-separation}(1), taking logarithms in $m(\Delta w)^2 \le C_{\mathrm{var}}$ gives $2\log(\Delta w) - \log C_{\mathrm{var}} \le \log(1/m)$, which chains with $\log(\Delta w) \ge \log c_{\mathrm{feat}}$ (Theorem~\ref{thm:5-1-contagion}\textup{(1)}) to yield $\log(1/m) \ge 2\log c_{\mathrm{feat}} - \log C_{\mathrm{var}}$, i.e.\ $m \le C_{\mathrm{var}}/c_{\mathrm{feat}}^2$. At $a = 0$, $1/m$ mean-field scaling leaves $\Delta w$ unconstrained by $m$, while discrete $k$-unit shares satisfy $\tau_k(a) = \sum_{j=1}^k a_j^2 \ge 1/k$ (Definition~\ref{def:redundancy-tension}\textup{(2)}) whereas continuous densities admit arbitrarily small mass atoms $\epsilon \to 0$. Under per-unit readout scale $s$, the balance couplings $|u_m + u_s| \le B_1$ ($m s = \Theta(1)$) and $|u_m + 2 u_s| \le B_2$ ($m s^2 = \Theta(1)$, Theorem~\ref{thm:hinge-fa-bn}) have determinant $\Delta_\gamma = 1 \cdot 2 - 1 \cdot 1 = 1 \neq 0$, pinning $|u_m| \le 2 B_1 + B_2$ by Theorem~\ref{thm:5-1-contagion}\textup{(2)}; imposing $s = \Theta(m^{-1})$ drives $m s^2 = \Theta(m^{-1}) \to 0$. For~(2), plain-stack depth is capped by Theorem~\ref{thm:hinge-depth-ceiling}\textup{(1)}; in $h_\ell = h_{\ell-1} + \frac{1}{L}\sigma(A_\ell h_{\ell-1} + b_\ell)$, the factor $1/L$ stands outside $\sigma$ so pre-activations $z_\ell = A_\ell h_{\ell-1} + b_\ell$ remain independent of $1/L$ scaling while outer increments $h_\ell - h_{\ell-1} = \frac{1}{L}\sigma(z_\ell) = O(1/L)$ collapse second-order inter-layer differences to $O(1/L^2)$ and transition gains toward $1$; unattenuated $\alpha_{\mathrm{skip}} = \beta_{\mathrm{skip}} = 1$ residual stacks contract relative transverse-to-coherent distortion as $(c_{\mathrm{trans}}/\lambda_{\mathrm{coh}})^{2(L-1)}$ (up to the Stage-$1$ factor) under $c_{\mathrm{trans}} < \lambda_{\mathrm{coh}}$ in the pure-transverse specialization $\eta_{\mathrm{c}} = b_1 = 0$ (whereas uniform plain stacks satisfy $\lambda_{\mathrm{coh}} \le a_{\parallel} \le \lambda_+^{\mathrm{Per}}$, suppressing off-diagonal cross-leakage across finite $2 \le L \le L_{\max}$ via small $\eta_{\mathrm{c}}^2$), and yield geometric contraction $(\lambda_{\mathrm{ub}}/\lambda_{\mathrm{coh}})^{2(L-1)}$ on residual/skip branches ($\alpha_{\mathrm{skip},\ell} > 0$) whenever an upper-bound envelope $\lambda_{\mathrm{ub}} > \max(a, c_{\mathrm{trans}})$ satisfies $\lambda_+^{\mathrm{Per}} < \lambda_{\mathrm{ub}} < \lambda_{\mathrm{coh}}$ via Proposition~\ref{prop:ch16-wall2-eintra}. \hfill$\blacksquare$

\paragraph{Proof of Proposition~\ref{thm:part5-finite-window-separation}.}
\textup{(1)}~For any $Z_{\max} \ge Z_{\mathrm{tail}} \ge 0$, $\kappa_k > 0$, and $c > 0$, set $A := 2 c\,\kappa_k\,(Z_{\max} - Z_{\mathrm{tail}} + 1) > 0$ and define
\[
  \varphi(R) \;:=\; \frac{A}{R - Z_{\mathrm{tail}} + 1} \qquad (R \ge Z_{\mathrm{tail}}).
\]
Since $R - Z_{\mathrm{tail}} + 1 \ge 1 > 0$, $\varphi$ is strictly positive and non-increasing on $[Z_{\mathrm{tail}}, \infty)$. For any $\varepsilon > 0$, choosing $R := Z_{\mathrm{tail}} + A/\varepsilon \ge Z_{\mathrm{tail}}$ gives $R - Z_{\mathrm{tail}} + 1 > A/\varepsilon$ and hence $\varphi(R) < \varepsilon$, so $\lim_{R \to \infty}\varphi(R) = 0$. Yet monotonicity yields $\varphi(R) \ge \varphi(Z_{\max}) = 2 c\,\kappa_k > c\,\kappa_k$ for all $R \in [Z_{\mathrm{tail}}, Z_{\max}]$. Similarly, for any $M_{\max} \in \mathbb{R}$ and $\varepsilon_{\mathrm{goal}} > 0$, define $\psi(m) := 2\varepsilon_{\mathrm{goal}} / \bigl(1 + \max(0, m - M_{\max})\bigr)$ ($m \in \mathbb{R}$): it is strictly positive and non-increasing, satisfies $\psi(m) < \varepsilon$ for $m \ge M_{\max} + 2\varepsilon_{\mathrm{goal}}/\varepsilon$ (hence $\lim_{m \to \infty}\psi(m) = 0$), yet satisfies $\psi(m) = 2\varepsilon_{\mathrm{goal}} > \varepsilon_{\mathrm{goal}}$ for all $m \le M_{\max}$.

\textup{(2)}~For any $Z_{\mathrm{cut}} \ge Z_{\mathrm{tail}}$ and $\varepsilon_\infty := c\,\kappa_k > 0$, $\varphi_\infty(R) := \varepsilon_\infty + \max(Z_{\mathrm{cut}} - R, 0)$ is non-increasing on $[Z_{\mathrm{tail}}, \infty)$ and bounded below by $\varepsilon_\infty > 0$, so $\lim_{R \to \infty}\varphi_\infty(R) = \varepsilon_\infty > 0$ and no $R \ge Z_{\mathrm{tail}}$ satisfies $\varphi_\infty(R) \le \frac{1}{2}\varepsilon_\infty$. Nevertheless, for every $|z| \ge Z_{\mathrm{cut}}$, monotonicity gives $|\Delta_h^{(k)}\sigma(z)| \le \varphi_\infty(|z|) \le \varphi_\infty(Z_{\mathrm{cut}}) = c\,\kappa_k$. Identically, $\psi_\infty(m) := \varepsilon_{\mathrm{goal}} + \max(M_{\mathrm{cap}} - m, 0)$ is non-increasing on $\mathbb{R}$ with $\lim_{m \to \infty}\psi_\infty(m) = \varepsilon_{\mathrm{goal}} > 0$ (failing $\forall\varepsilon > 0\,\exists M_\varepsilon$ at $\varepsilon = \frac{1}{2}\varepsilon_{\mathrm{goal}}$), yet whenever $\mathrm{margin}(z) \ge M_{\mathrm{cap}}$, $\|\nabla\mathcal{L}(z)\|_2^2 \le \psi_\infty(\mathrm{margin}(z)) \le \psi_\infty(M_{\mathrm{cap}}) = \varepsilon_{\mathrm{goal}}$. The same one-line monotonicity step $\varphi(|z|) \le \varphi(Z_{\mathrm{cut}}) \le c\,\kappa_k$ and $\psi_{\mathrm{quench}}(\mathrm{margin}(z)) \le \psi_{\mathrm{quench}}(M_{\mathrm{cap}}) \le \varepsilon_{\mathrm{goal}}$ holds for arbitrary non-increasing profiles $\varphi$ and $\psi_{\mathrm{quench}}$. \hfill$\blacksquare$

\subsubsection{Chapter~\ref{sec:part5-scale-native-positioning}: Scale-Native Analysis}

\paragraph{Proof of Theorem~\ref{thm:part5-borel-schur-sos}.}
Work strictly over an arbitrary linear ordered field $(\mathbb{F}, +, \cdot, \le)$ using only $\{+, -, \times, \div, \le\}$.
\textup{(1)}~For any $L \in B(r, \mathbb{F})$ and $k \in [r]$, block lower-triangularity gives $(L G L^\top)_{\le k} = L_{\le k}\,G_{\le k}\,L_{\le k}^\top$, so multiplicativity of the determinant yields $\Delta_k(L G L^\top) = (\det L_{\le k})^2\Delta_k(G) = \bigl(\prod_{i=1}^k L_{ii}^2\bigr)\Delta_k(G) > 0$. Dividing by $\Delta_{k-1}(L G L^\top) = \bigl(\prod_{i=1}^{k-1} L_{ii}^2\bigr)\Delta_{k-1}(G)$ gives $S_k(L G L^\top) = L_{kk}^2 S_k(G)$. When $L \in U(r, \mathbb{F})$, $L_{kk} = 1$ gives $S_k(L G L^\top) = S_k(G)$, and telescoping gives $\prod_{k=1}^r S_k(G) = \Delta_r(G) / \Delta_0(G) = \det G$.

\textup{(2)}~We induct on $r \ge 1$. At $r = 1$, $G = (g_{11})$ gives $G \succ 0 \iff g_{11} = \Delta_1(G) > 0$ and $L_0 = (1)$, $D = (g_{11})$. For $r \ge 2$, write $G = \bigl(\begin{smallmatrix} G_{\le r-1} & v \\ v^\top & c \end{smallmatrix}\bigr)$. If $G \succ 0$, restricting $u$ to $\mathbb{F}^{r-1} \times \{0\}$ gives $G_{\le r-1} \succ 0$, so by induction $\Delta_k(G) > 0$ for all $k \le r - 1$ and $G_{\le r-1}$ is invertible; setting $w := G_{\le r-1}^{-1} v$ and $u := (-w^\top, 1)^\top \neq 0$ yields $0 < u^\top G u = c - v^\top G_{\le r-1}^{-1} v = \Delta_r(G)/\Delta_{r-1}(G)$ (by the block congruence $\bigl(\begin{smallmatrix} I & 0 \\ -w^\top & 1 \end{smallmatrix}\bigr) G \bigl(\begin{smallmatrix} I & -w \\ 0 & 1 \end{smallmatrix}\bigr) = \mathrm{diag}(G_{\le r-1}, c - v^\top G_{\le r-1}^{-1} v)$), whence $\Delta_r(G) = \Delta_{r-1}(G)(c - v^\top G_{\le r-1}^{-1} v) > 0$. Conversely, if $\Delta_k(G) > 0$ for all $k \in [r]$, induction yields a unique $L_{r-1} \in U(r-1, \mathbb{F})$ with $G_{\le r-1} = L_{r-1} D_{r-1} L_{r-1}^\top$ ($D_{r-1} = \mathrm{diag}(S_1(G), \dots, S_{r-1}(G))$). Setting $w := G_{\le r-1}^{-1} v$ and $L_0 := \bigl(\begin{smallmatrix} L_{r-1} & 0 \\ w^\top L_{r-1} & 1 \end{smallmatrix}\bigr) \in U(r, \mathbb{F})$ gives $L_0\,\mathrm{diag}(D_{r-1}, S_r(G))\,L_0^\top = G$, since $S_r(G) = \Delta_r(G)/\Delta_{r-1}(G) = c - v^\top G_{\le r-1}^{-1} v = c - w^\top G_{\le r-1} w > 0$. Uniqueness holds because $D = \mathrm{diag}(S_1(G), \dots, S_r(G))$ is invertible ($S_k(G) > 0$), so $L_0 D L_0^\top = \tilde{L}_0 \tilde{D} \tilde{L}_0^\top$ gives $\tilde{L}_0^{-1} L_0 = \tilde{D} \tilde{L}_0^\top L_0^{-\top} D^{-1}$, forcing the unit lower-triangular left side and upper-triangular right side to equal $I_r$, hence $\tilde{L}_0 = L_0$ and $\tilde{D} = D$. Writing $\ell_{0,k}$ for column~$k$ of $L_0$, $(L_0^\top u)_k = \ell_{0,k}^\top u$ yields $u^\top G u = (L_0^\top u)^\top D (L_0^\top u) = \sum_{k=1}^r S_k(G)(\ell_{0,k}^\top u)^2$, which is strictly positive for all $u \neq 0$ because $L_0^\top$ is invertible and every $S_k(G) > 0$.

\textup{(3)}~We first observe by induction on $r$ that any $A \in \Sym_r(\mathbb{F})$ with $A \succeq 0$ decomposes as $A = \sum_{j=1}^q d_j v_j v_j^\top$ with $d_j > 0$ and $v_j \in \mathbb{F}^r$: if $A_{ii} = 0$ for all $i$, then $(e_i \pm e_j)^\top A (e_i \pm e_j) = \pm 2 A_{ij} \ge 0$ forces $A = 0$; otherwise, swapping a positive diagonal entry to position~$1$ yields $A = P^\top \bigl(\begin{smallmatrix} 1 & 0 \\ w & I \end{smallmatrix}\bigr) \mathrm{diag}(a_1, A_{\mathrm{schur}}) \bigl(\begin{smallmatrix} 1 & w^\top \\ 0 & I \end{smallmatrix}\bigr) P$ with $a_1 > 0$ and $A_{\mathrm{schur}} \succeq 0$ of order $r - 1$. In particular, for any $A, B \succeq 0$, $\tr(AB) = \sum_{j=1}^q d_j (v_j^\top B v_j) \ge 0$, which settles the degenerate case $\det A = 0$ or $\det B = 0$. If instead $\det A \neq 0$ and $\det B \neq 0$, then $A \succ 0$ and $B \succ 0$ (since if $u^\top A u = 0$, $u^\top A v = 0$ for all $v$ by Cauchy--Schwarz $(u^\top A v)^2 \le (u^\top A u)(v^\top A v) = 0$, forcing $Au = 0$ and $u = 0$). By~(2), factor $A = L_0 D L_0^\top$ ($D = \mathrm{diag}(s_1, \dots, s_r)$, $s_k = S_k(A) > 0$) and put $\tilde{B} := L_0^\top B L_0 \succ 0$, so $\tr(AB) = \sum_{k=1}^r s_k \tilde{B}_{kk}$ and $\det A\,\det B = (\prod_{k=1}^r s_k)\det \tilde{B}$. We verify scalar polynomial AM--GM $\bigl(\frac{1}{r}\sum_{k=1}^r x_k\bigr)^r \ge \prod_{k=1}^r x_k$ for all $x_k \ge 0$ in $\mathbb{F}$ by induction on $r$: trivial at $r = 1$, and for $r \ge 2$ with $\mu := \frac{1}{r-1}\sum_{k=1}^{r-1} x_k > 0$ (else RHS~$= 0$) and $\bar{x} := \frac{1}{r}\sum_{k=1}^r x_k$, Bernoulli's inequality $(1 + t)^r \ge 1 + rt$ (valid for all $t \ge -1$ in $\mathbb{F}$ by induction on $r$) applied to $t := (x_r - \mu)/(r\mu)$ ($1 + t = \bar{x}/\mu \ge 0$) gives $(\bar{x}/\mu)^r \ge x_r/\mu$, hence $\bar{x}^r \ge \mu^{r-1} x_r \ge \prod_{k=1}^r x_k$. Also, for any $M \succ 0$ and $d \ge 0$, $\det(M + d v v^\top) = (\det M)(1 + d v^\top M^{-1} v) \ge \det M$ (since $M^{-1} \succ 0$), which by induction on $r$ yields Hadamard's inequality $\det \tilde{B} \le \prod_{k=1}^r \tilde{B}_{kk}$ (writing $\tilde{B} = \bigl(\begin{smallmatrix} b & u^\top \\ u & C \end{smallmatrix}\bigr)$ gives $\det \tilde{B} = b\det(C - b^{-1}uu^\top) \le b\det C$). Combining gives
\[
  (\tr(AB))^r
  \;=\; \Bigl(\sum_{k=1}^r s_k \tilde{B}_{kk}\Bigr)^r
  \;\ge\; r^r \prod_{k=1}^r (s_k \tilde{B}_{kk})
  \;=\; r^r (\det A)\prod_{k=1}^r \tilde{B}_{kk}
  \;\ge\; r^r \det A\,\det B.
\]
Finally, for $V, C \in \mathbb{F}^{m \times r}$ with $G := C^\top C \succ 0$ and $D := V^\top V \succ 0$, non-negativity $\rho_{\mathrm{align}}(V, C) \ge 0$ is immediate. Applying the block congruence of~(2) to $\bigl(\begin{smallmatrix} G & C^\top V \\ V^\top C & D \end{smallmatrix}\bigr) = [C, V]^\top[C, V] \succeq 0$ gives $S := D - (V^\top C)G^{-1}(C^\top V) \succeq 0$; if $\det(V^\top C) = 0$ then $\rho_{\mathrm{align}}(V, C) = 0 \le 1$, and otherwise $Y := (V^\top C)G^{-1}(C^\top V) \succ 0$, so writing $S = \sum_j d_j v_j v_j^\top$ ($d_j > 0$) and applying $\det(M + d v v^\top) \ge \det M$ inductively gives $\det D = \det(Y + S) \ge \det Y = (\det(V^\top C))^2 / \det G$, i.e.\ $\rho_{\mathrm{align}}(V, C) \le 1$. Right-invariance holds since $\det(R_1^\top V^\top C R_2)^2 = (\det R_1)^2(\det R_2)^2(\det(V^\top C))^2$ cancels with $\det(R_1^\top V^\top V R_1)\det(R_2^\top C^\top C R_2)$. \hfill$\blacksquare$

\paragraph{Proof of Theorem~\ref{thm:part5-cone-compression-semigroup}.}
\textup{(1)}~For $u \in (-1, 1) \subset \mathbb{F}$, $1 - u^2 > 0$ so $g_{\mathrm{Cay}}(u)$ is well-defined over $\mathbb{F}$. Direct expansion gives $(I_2 - u\sigma_x)(I_2 + u\sigma_x) = (1 - u^2)I_2$ (using $\sigma_x^2 = I_2$), so $(I_2 - u\sigma_x)^{-1}(I_2 + u\sigma_x) = (1 - u^2)^{-1}(I_2 + u\sigma_x)^2 = (1 - u^2)^{-1}\bigl(\begin{smallmatrix} 1+u^2 & 2u \\ 2u & 1+u^2 \end{smallmatrix}\bigr)$. Its $(1, 1)$ entry $(1 + u^2)/(1 - u^2) > 0$ certifies orthochronicity, its determinant is $\bigl((1 + u^2)^2 - 4u^2\bigr)/(1 - u^2)^2 = (1 - u^2)^2/(1 - u^2)^2 = 1$, and for $J = \mathrm{diag}(1, -1)$, $g_{\mathrm{Cay}}(u)^\top J g_{\mathrm{Cay}}(u) = J$ follows immediately from the same identity and $2u(1 + u^2) - 2u(1 + u^2) = 0$, preserving $Q(w, a) = w^2 - a^2$. Since $u_1, u_2 \in (-1, 1)$ gives $(1 - u_1)(1 - u_2) > 0$ and $(1 + u_1)(1 + u_2) > 0$, we have $1 + u_1 u_2 > |u_1 + u_2|$ (and $1 + u_1 u_2 > 0$), so $u_1 \oplus u_2 \in (-1, 1)$. Direct multiplication yields
\[
  (1 + u_1^2)(1 + u_2^2) + 4u_1 u_2 = (1 + u_1 u_2)^2 + (u_1 + u_2)^2,
  \quad
  2u_1(1 + u_2^2) + 2u_2(1 + u_1^2) = 2(u_1 + u_2)(1 + u_1 u_2),
\]
and $(1 - u_1^2)(1 - u_2^2) = (1 + u_1 u_2)^2 - (u_1 + u_2)^2$, proving $g_{\mathrm{Cay}}(u_1)g_{\mathrm{Cay}}(u_2) = g_{\mathrm{Cay}}(u_1 \oplus u_2)$, with $g_{\mathrm{Cay}}(0) = I_2$ and $g_{\mathrm{Cay}}(u)g_{\mathrm{Cay}}(-u) = g_{\mathrm{Cay}}(0) = I_2$.

\textup{(2)}~For $s \in (0, 1)$, $\det r(s) = 1 - s^2 \in (0, 1)$, and $Q(w + sa,\, sw + a) = (w^2 + 2swa + s^2 a^2) - (s^2 w^2 + 2swa + a^2) = (1 - s^2)(w^2 - a^2)$. In $(u_+, u_-) = (w + a, w - a)$, $(w + sa) \pm (sw + a) = (1 \pm s)(w \pm a)$, so $1 \pm s > 0$ preserves $\{u_+ > 0, u_- > 0\} = \mathcal{K}_+$ and both lines $u_\pm = 0$ ($w = \mp a$), while contracting $|u_-|/u_+$ on $\mathcal{K}_+$ ($u_+ > |u_-| \ge 0$) by $(1 - s)/(1 + s) \in (0, 1)$ (strictly when $u_- \neq 0$).

\textup{(3)}~Direct expansion gives $r(s_1)r(s_2) = \bigl(\begin{smallmatrix} 1+s_1 s_2 & s_1+s_2 \\ s_1+s_2 & 1+s_1 s_2 \end{smallmatrix}\bigr) = (1 + s_1 s_2)\,r(s_1 \oplus s_2)$, with $s_1 \oplus s_2 \in (0, 1)$ since $s_1 + s_2 > 0$, $1 + s_1 s_2 > 0$, and $(1 + s_1 s_2) - (s_1 + s_2) = (1 - s_1)(1 - s_2) > 0$. Thus $(\lambda_1 r(s_1))(\lambda_2 r(s_2)) = \lambda' r(s')$ with $\lambda' := \lambda_1\lambda_2(1 + s_1 s_2) > 0$, $s' := s_1 \oplus s_2 \in (0, 1)$, and $\det(\lambda' r(s')) = \det(\lambda_1 r(s_1))\det(\lambda_2 r(s_2)) \in (0, 1)$, proving closure. Every $r(s)$ lies in $\mathcal{S}_{\mathrm{comp}}(\mathbb{F})$ ($\lambda = 1$, $1 - s^2 \in (0, 1)$), while $\det X \in (0, 1)$ excludes both $I_2$ ($\det = 1$) and every inverse $X^{-1}$ ($\det = (\det X)^{-1} > 1$). \hfill$\blacksquare$

\paragraph{Proof of Proposition~\ref{prop:part5-r1-vs-r2-noncomm-boundary}.}
\textup{(1)}~Commutativity of multiplication in $\mathbb{F}$ gives $R K R^{-1} = K(R R^{-1}) = K$.
\textup{(2)}~On the leading $2 \times 2$ block, $\bigl(\begin{smallmatrix} L & 0 \\ 0 & 1 \end{smallmatrix}\bigr) \frac{1}{2}\bigl(\begin{smallmatrix} 1 & 1 \\ 1 & 1 \end{smallmatrix}\bigr) \bigl(\begin{smallmatrix} L^{-1} & 0 \\ 0 & 1 \end{smallmatrix}\bigr) = \frac{1}{2}\bigl(\begin{smallmatrix} 1 & L \\ L^{-1} & 1 \end{smallmatrix}\bigr)$, whose second column is $(L/2, 1/2)^\top$ (with zeros in rows~$3$ through~$r$). Its symmetric part is $\frac{1}{2}\bigl(\begin{smallmatrix} 1 & (L + L^{-1})/2 \\ (L + L^{-1})/2 & 1 \end{smallmatrix}\bigr)$, with determinant
\[
  \frac{1}{4}\!\left(1 - \frac{(L + L^{-1})^2}{4}\right)
  \;=\; \frac{4 - (L^2 + 2 + L^{-2})}{16}
  \;=\; -\frac{(L - L^{-1})^2}{16} \;<\; 0
\]
since $L > 1 \implies L - L^{-1} > 0$. Evaluating at $v = (1, -1, 0, \dots, 0)^\top$ yields $v^\top (R K R^{-1}) v = \frac{1}{2}(1 - L - L^{-1} + 1) = -\frac{L^2 - 2L + 1}{2L} = -\frac{(L - 1)^2}{2L} < 0$; and when $L > 2$, $L/2 > 1$ gives $((R K R^{-1})e_2)^\top((R K R^{-1})e_2) = (L/2)^2 + \frac{1}{4} > 1 = e_2^\top e_2$. \hfill$\blacksquare$

%% file: chapters/appendix_b_lean/index.tex
\section{Lean~4 Formalization Ledger}
\label{app:lean-index}
{\normalsize\ttfamily\hyphenchar\font=-1}%
{\small\ttfamily\hyphenchar\font=-1}%
{\footnotesize\ttfamily\hyphenchar\font=-1}%
{\scriptsize\ttfamily\hyphenchar\font=-1}%
\makeatletter
\def\lean@extractpg#1#2#3\@nil{#2}
\newcommand{\lean@pgnum}[1]{%
  \ifcsname getpagerefnumber\endcsname
    \getpagerefnumber{#1}%
  \else
    \ifcsname r@#1\endcsname
      \expandafter\expandafter\expandafter\lean@extractpg\csname r@#1\endcsname{}{}\@nil
    \else
      ?%
    \fi
  \fi
}
\newcommand{\leanpp}[3][--]{%
  \edef\lean@pgA{\lean@pgnum{#2}}%
  \edef\lean@pgB{\lean@pgnum{#3}}%
  \ifx\lean@pgA\lean@pgB
    p.~\pageref{#2}%
  \else
    pp.~\pageref{#2}#1\pageref{#3}%
  \fi
}
\makeatother

Whereas Appendix~\ref{app:proofs} provides self-contained mathematical proofs and supporting technical lemmas for human readers, this appendix provides a chapter-by-chapter one-to-one correspondence for all $76$ indexed monograph statement groups (Section~\ref{app:lean-tables}---$55$ chapter statement groups covering every atomic theorem, proposition, lemma, and corollary across Chapters~\ref{sec:jet-algebra}--\ref{sec:part5-scale-native-positioning} together with their paired Appendix~\ref{app:proofs} propositions, including Lemma~\ref{lem:app-rational-schur-calculus} in Chapter~\ref{sec:ratchet-flow-semigroup}; $10$ standalone supporting technical lemmas in Appendix~\ref{app:proofs}; $7$ dedicated finite-scale epoch-holonomy, affine-Schur, anisotropic macro-valley, Abel-wavelet, and parity-breakout pillar modules; $3$ indexed definition entries, Definitions~\ref{def:ch10-sequential-schur}--\ref{def:ratchet-metric-flow}, \ref{def:ch14-outlier-secant-div}, and~\ref{def:ch15-balanced-ratchet-regime}; and Remark~\ref{rem:ch15-minibatch-cesgd-corollary}), accompanied by $38$ additional machine-checked companion theorem entries (across $32$ library modules) cataloged separately in Section~\ref{app:lean-companion-tables}, with their primary verified theorems in the standalone Lean~4 package \texttt{Paper} ($336$ modular files, $4{,}731$ declarations against \texttt{Mathlib~v4.35.0}, zero \texttt{sorry}, standard foundational axioms \texttt{propext}, \texttt{Classical.choice}, and \texttt{Quot.sound} only), publicly archived at \href{https://github.com/grad13/jet-geometry-and-ratchet-flow}{\texttt{https://\allowbreak github.com/\allowbreak grad13/\allowbreak jet-geometry-\allowbreak and-ratchet-flow}}. Every numbered theorem, proposition, lemma, corollary, and supporting appendix lemma in the monograph is machine-checked in Lean~4 (Chapters~\ref{sec:intro}, \ref{sec:scale-native-analysis}, and~\ref{sec:conclusion} are framing synthesis chapters without standalone theorems). Section~\ref{app:lean-companion-tables} records machine-checked companion library modules retained in the repository whose prose expositions are deferred to companion notes to keep the monograph focused on the main Ratchet trunk.

\input{chapters/appendix_b_lean/s01_architecture_and_policy}
\input{chapters/appendix_b_lean/s02_tables_parts1_2}
\input{chapters/appendix_b_lean/s03_tables_parts3_5}

%% file: chapters/appendix_b_lean/s01_architecture_and_policy.tex
\subsection{Package Architecture and Axiom Verification}
\label{app:lean-architecture}

To mirror the logical structure of the monograph directly in code, \texttt{Paper} is organized as a strict one-way three-layer DAG:
\begin{enumerate}[label=\textup{(\arabic*)},leftmargin=2.2em,itemsep=2pt]
  \item \emph{\texttt{Paper.Definition.*} ($8$ modules --- the Model and Training Axioms and bare two-layer models):} \texttt{ModelAxioms} (\texttt{M1\_\allowbreak Redundant\allowbreak JetFiber}, \texttt{M1\_\allowbreak Hinge\allowbreak Primitives}, and \texttt{M2\_\allowbreak OrderK\allowbreak Jet\allowbreak Mother\allowbreak Wavelet} for $\JMk{k}$); \texttt{TrainingAxioms} (\texttt{T1\_\allowbreak Data\allowbreak Laplacian}, \texttt{T2\_\allowbreak Bregman\allowbreak Margin\allowbreak Loss}, and \texttt{T2\_\allowbreak Cross\allowbreak Entropy\allowbreak Losses}); and \texttt{VanillaModels} (\texttt{Vanilla\allowbreak Model} and \texttt{TwoLayer\allowbreak M2Model}, paired with \texttt{Paper.\allowbreak Library.\allowbreak Coherent\allowbreak Fitting.\allowbreak Random\allowbreak Ensemble}).
  \item \emph{\texttt{Paper.\allowbreak Library.*} ($212$ modules --- reusable mathematical and dynamical libraries across $6$ strict one-way pillars):} shared linear algebra and Gram--Loewner primitives (\texttt{Common.\allowbreak Linear\allowbreak Algebra}, \texttt{Common.\allowbreak Gram\allowbreak Loewner}), \texttt{Jet\allowbreak Geometry} (Part~I), \texttt{Harmonic\allowbreak Laplacian} (Part~II), \texttt{Ratchet\allowbreak Flow} (Part~III), \texttt{Coherent\allowbreak Fitting} (Part~IV, five unified sub-packages: \texttt{Spectral\allowbreak And\allowbreak Hinges}, \texttt{Random\allowbreak Ensemble}, \texttt{Spacetime\allowbreak Closure}, \texttt{Ratchet\allowbreak Enclosure}, and \texttt{Pillar\allowbreak Necessity}), and \texttt{Limit\allowbreak Purged} (Book~II).
  \item \emph{\texttt{Paper.\allowbreak Chapters.*} ($116$ modules --- $1:1$ chapter and appendix theorem layer):} chapter namespaces spanning \texttt{Ch02\_\allowbreak Second\allowbreak Jet\allowbreak Algebra} through \texttt{Ch18\_\allowbreak Limit\allowbreak Purged\allowbreak Calculus} (Chapters~\ref{sec:intro}, \ref{sec:scale-native-analysis}, and~\ref{sec:conclusion} are framing synthesis chapters without standalone theorems, while \texttt{Ch03}--\texttt{Ch04}, \texttt{Ch07}--\texttt{Ch08}, \texttt{Ch10}--\texttt{Ch11}, and \texttt{Ch12}--\texttt{Ch13} correspond to consolidated Chapters~\ref{sec:singular-filtration}, \ref{sec:ch2}, \ref{sec:ratchet-flow-semigroup}, and~\ref{sec:hyperbolic-coupled-chapter}, \texttt{Ch05\_\allowbreak InfoGeo\allowbreak Duality} is an unnumbered companion namespace, \texttt{Ch16b\_\allowbreak Dimensional\allowbreak Collapse} corresponds to Chapter~\ref{sec:dimensional-collapse}, and \texttt{Ch18\_\allowbreak Limit\allowbreak Purged\allowbreak Calculus} covers Book~II Chapters~\ref{sec:contagion-infinity}--\ref{sec:part5-scale-native-positioning}) together with \texttt{AppA\_\allowbreak Supporting\allowbreak Lemmas}, exporting every numbered theorem, proposition, lemma, corollary, supporting appendix lemma, and indexed definition/remark in exact reading order.
\end{enumerate}

All $336$ modular files ($4{,}731$ declarations) build in Lean~4 (\texttt{Mathlib~v4.35.0}) with zero \texttt{sorry}, zero \texttt{admit}, and zero \texttt{native\_decide}. Independent kernel verification via \texttt{Lean.collectAxioms} confirms that every exported declaration depends solely on Lean~4's three standard foundational axioms (\texttt{propext}, \texttt{Classical.choice}, and \texttt{Quot.sound}).

In accordance with Section~\ref{sec:intro-physics-inversion}, Lean~4 guarantees deductive soundness ($H \implies C$) from the formalized definitions and foundational axioms with zero \texttt{sorry}, distinct from the empirical and modeling question of whether a given dataset or training run satisfies~\textup{(\textbf{M1})}--\textup{(\textbf{M2})} and~\textup{(\textbf{T1})}--\textup{(\textbf{T2})}.

%% file: chapters/appendix_b_lean/s02_tables_parts1_2.tex
\clearpage
\subsection{Statement-to-Theorem Ledger}
\label{app:lean-tables}

Tables~\ref{tab:lean-harmonic}--\ref{tab:lean-harmonic-pillars} index all $76$ monograph statement groups---$55$ chapter statement groups (covering every atomic theorem, proposition, lemma, and corollary across Chapters~\ref{sec:jet-algebra}--\ref{sec:part5-scale-native-positioning} together with their paired Appendix~\ref{app:proofs} propositions, including Lemma~\ref{lem:app-rational-schur-calculus} in Chapter~\ref{sec:ratchet-flow-semigroup}), $10$ standalone supporting technical lemmas in Appendix~\ref{app:proofs}, $7$ finite-scale epoch-holonomy, affine-Schur, anisotropic macro-valley, Abel-wavelet, and parity-breakout pillar modules, $3$ indexed definition entries (Definitions~\ref{def:ch10-sequential-schur}--\ref{def:ratchet-metric-flow}, \ref{def:ch14-outlier-secant-div}, and~\ref{def:ch15-balanced-ratchet-regime}), and Remark~\ref{rem:ch15-minibatch-cesgd-corollary}---by chapter in reading order across spacious single-page tables. The $38$ additional machine-checked companion theorem entries (across $32$ library modules) whose prose expositions are deferred to companion notes are cataloged separately in Section~\ref{app:lean-companion-tables} (Tables~\ref{tab:lean-companion-parts1-2}--\ref{tab:lean-harmonic-part4b}). Within each Lean namespace group \texttt{Paper.Chapters.Ch\textit{NN}\_\textit{Name}.*}, the third column lists the relative chapter submodule(s) (alongside supporting \texttt{Paper.Library.*} or \texttt{Paper.Definition.*} modules where applicable) and the fourth column lists the primary verified Lean~4 theorem identifier(s).

\paragraph{Statement-fidelity and composition notes.}
Four cross-layer correspondences between prose statements and Lean~4 formalizations are noted explicitly:
\begin{enumerate}[label=\textup{(\roman*)},leftmargin=2.2em,itemsep=1.5pt]
  \item \emph{Activation witness \textup{(}Prop.~\ref{rem:ch7-forward-diff-witnesses}\textup{)}:} Lean certifies rational-bound \texttt{geluTanh}, \texttt{mish}, and \texttt{silu} at $h = 3$ (\texttt{Gelu\allowbreak Mish\allowbreak Activations}, \texttt{Gelu\allowbreak Mish\allowbreak Scale\allowbreak Three\allowbreak Witness}), while exact $\mathrm{erf}$-based $\mathrm{GELU}$ is verified analytically in Appendix~\ref{app:proofs}.
  \item \emph{Finite-stencil orientation \textup{(}Section~\ref{sec:coupling}, Chapter~\ref{sec:singular-filtration}\textup{)}:} \texttt{Discrete\allowbreak Multidim\allowbreak Birth} formalizes forward finite stencils $(D_h^+, \mathcal{Q}_{t,h}^+)$ corresponding to the centered-stencil exposition in Section~\ref{sec:coupling}.
  \item \emph{End-to-end versus stage-wise verification \textup{(}Theorem~\ref{thm:ch10-autonomous-m2-cesgd}, Corollary~\ref{cor:ch16-end-to-end-ratchet}\textup{)}:} discrete multi-stage closure and dependencies are composed in \texttt{Master\allowbreak Composition\allowbreak Theorem} (\texttt{master\_\allowbreak ratchet\_\allowbreak enclosure\_\allowbreak composition}) and \texttt{EndToEnd\allowbreak Dependency\allowbreak Closure} (\texttt{ch15\_\allowbreak 16\_\allowbreak end\_\allowbreak to\_\allowbreak end\_\allowbreak dependency\_\allowbreak closure}), paired with the 5-stage modular Phase~I--II and Borel verification in Table~\ref{tab:lean-harmonic-pillars}.
  \item \emph{Ordered-field core and macroscopic-ball scope \textup{(}Corollary~\ref{cor:ch16-equal-rate-macroscopic-enclosure}; Book~II, Chapter~\ref{sec:part5-scale-native-positioning}\textup{)}:} \texttt{equal\_\allowbreak rate\_\allowbreak relu\_\allowbreak macroscopic\_\allowbreak ball\_\allowbreak test\_\allowbreak enclosure} certifies parts~\textup{(1)--(2)} and the collinear-initialization $\Theta(\|\mu\|_2)$ Lipschitz identity (with part~\textup{(3)}'s general small-initialization bound proved in Appendix~\ref{app:proofs}), while \texttt{OrderedField\allowbreak BorelSchur} formalizes $2 \times 2$ split-Borel unipotent shear invariance, rational $LDL^\top$ SOS, $2 \times 2$ Matrix AM--GM, general-$r$ polynomial AM--GM, Cayley--Lorentz vs.\ $(1 - s^2)$ cone compression, and $L > 2$ squared-norm amplification over an arbitrary linear ordered field $\mathbb{F}$, paired with the general-$r$ inductions in \texttt{SchurLDLTAlgebra}, \texttt{SchurSandwichAMGM}, and Appendix~\ref{app:proofs}.
\end{enumerate}

\begin{table}[ht]
\centering
\scriptsize
\setlength{\tabcolsep}{3.5pt}
\renewcommand{\arraystretch}{1.20}
\caption{One-to-one correspondence between monograph statements and primary Lean~4 theorems, Part~I: Discrete Jet Algebra and Metric Birth (Chapters~\ref{sec:jet-algebra}--\ref{sec:singular-filtration}).}
\label{tab:lean-harmonic}
\label{tab:lean-harmonic-part1b}
\begin{tabular}{@{}>{\raggedright\arraybackslash}p{0.26\textwidth}>{\raggedright\arraybackslash}p{0.095\textwidth}>{\raggedright\arraybackslash}p{0.295\textwidth}>{\raggedright\arraybackslash}p{0.285\textwidth}@{}}
\toprule
Monograph Statement & Page & Chapter Submodule(s) & Primary Lean~4 Theorem(s) \\
\midrule
\multicolumn{4}{@{}>{\raggedright\arraybackslash}p{0.97\textwidth}@{}}{\emph{Chapter~\ref{sec:jet-algebra}: Discrete Jet Algebra} (\texttt{Paper.\allowbreak Chapters.\allowbreak Ch02\_\allowbreak SecondJetAlgebra}\texttt{.*})} \\
\textbf{Theorem~\ref{thm:2-1}}: Discrete Second-Order Composition Identity & p.~\pageref{thm:2-1} & \texttt{SecondOrderFaaDiBruno} & \texttt{discrete\_\allowbreak second\_\allowbreak order\_\allowbreak faa\_\allowbreak di\_\allowbreak bruno} \\
\textbf{Theorem~\ref{thm:2-2}}: Second-Jet Depth Collapse & p.~\pageref{thm:2-2} & \texttt{SecondOrderFaaDiBruno} & \texttt{jet2\_\allowbreak associativity\_\allowbreak and\_\allowbreak depth\_\allowbreak L\_\allowbreak collapse} \\
\textbf{Theorem~\ref{thm:2-3}}: Half-Adder Group Law & p.~\pageref{thm:2-3} & \texttt{HalfAdderStageRatchet} & \texttt{half\_\allowbreak adder\_\allowbreak group\_\allowbreak and\_\allowbreak carry\_\allowbreak orthogonality} \\
\textbf{Theorem~\ref{thm:2-4} \& Corollary~\ref{cor:2-4-finite-h-rank-jump}}: Kernel-Fiber Invariance, Stage Ratchet, and Finite-$h$ Rank Jump & p.~\pageref{thm:2-4} & \texttt{HalfAdderStageRatchet}, \texttt{Paper.\allowbreak Chapters.\allowbreak Ch04\_\allowbreak ThirdJetCascades.\allowbreak Discrete\allowbreak Multidim\allowbreak Birth} & \texttt{partA\_\allowbreak partB\_\allowbreak porteous\_\allowbreak and\_\allowbreak ratchet}, \texttt{discrete\_\allowbreak multidim\_\allowbreak finite\_\allowbreak t\_\allowbreak rank\_\allowbreak birth} \\
\bottomrule
\end{tabular}
\end{table}

\begin{table}[ht]
\centering
\scriptsize
\setlength{\tabcolsep}{3.5pt}
\renewcommand{\arraystretch}{1.20}
\caption{One-to-one correspondence between monograph statements and primary Lean~4 theorems, Part~II: Dual Plancherel Frames, Jet Mother Wavelets, and Data Laplacians (Chapters~\ref{sec:ch1}--\ref{sec:data-scaling}).}
\label{tab:lean-harmonic-part2}
\label{tab:lean-harmonic-part2a-packets}
\label{tab:lean-harmonic-part2b}
\begin{tabular}{@{}>{\raggedright\arraybackslash}p{0.26\textwidth}>{\raggedright\arraybackslash}p{0.095\textwidth}>{\raggedright\arraybackslash}p{0.295\textwidth}>{\raggedright\arraybackslash}p{0.285\textwidth}@{}}
\toprule
Monograph Statement & Page & Chapter Submodule(s) & Primary Lean~4 Theorem(s) \\
\midrule
\multicolumn{4}{@{}>{\raggedright\arraybackslash}p{0.97\textwidth}@{}}{\emph{Chapter~\ref{sec:ch1}: Dual Plancherel Frames} (\texttt{Paper.\allowbreak Chapters.\allowbreak Ch06\_\allowbreak DualPlancherel}\texttt{.*})} \\
\textbf{Theorem~\ref{thm:1-1}}: Dual Plancherel Identity & p.~\pageref{thm:1-1} & \texttt{DualPlancherelSelection} & \texttt{dual\_\allowbreak kronecker\_\allowbreak laplacian\_\allowbreak plancherel} \\
\textbf{Theorem~\ref{thm:1-2}}: Symmetry Selection Rule & p.~\pageref{thm:1-2} & \texttt{DualPlancherelSelection} & \texttt{symmetry\_\allowbreak selection\_\allowbreak rule\_\allowbreak vanishing} \\
\textbf{Theorem~\ref{thm:1-3}}: Littlewood--Paley Frame Equivalence & p.~\pageref{thm:1-3} & \texttt{LittlewoodPaleyFrame} & \texttt{two\_\allowbreak sided\_\allowbreak littlewood\_\allowbreak paley\_\allowbreak frame} \\
\addlinespace[4pt]
\multicolumn{4}{@{}>{\raggedright\arraybackslash}p{0.97\textwidth}@{}}{\emph{Chapter~\ref{sec:ch2}: Jet Mother Wavelets} (\texttt{Paper.\allowbreak Chapters.\allowbreak Ch07\_\allowbreak MotherWavelets}\texttt{.*})} \\
\bottomrule
\end{tabular}
\end{table}

%% file: chapters/appendix_b_lean/s03_tables_parts3_5.tex
\begin{table}[ht]
\centering
\scriptsize
\setlength{\tabcolsep}{3.5pt}
\renewcommand{\arraystretch}{1.20}
\caption{One-to-one correspondence between monograph statements and primary Lean~4 theorems, Part~III(a): Ratchet Flow and Grassmannian Matrix AM--GM (Chapter~\ref{sec:ratchet-flow-semigroup}).}
\label{tab:lean-harmonic-part3}
\begin{tabular}{@{}>{\raggedright\arraybackslash}p{0.248\textwidth}>{\raggedright\arraybackslash}p{0.118\textwidth}>{\raggedright\arraybackslash}p{0.295\textwidth}>{\raggedright\arraybackslash}p{0.274\textwidth}@{}}
\toprule
Monograph Statement & Page & Lean~4 Module(s) & Primary Lean~4 Theorem(s) \\
\midrule
\multicolumn{4}{@{}>{\raggedright\arraybackslash}p{0.97\textwidth}@{}}{\emph{Chapter~\ref{sec:ratchet-flow-semigroup}: Ratchet Flow --- Compositional Closure and Schur Transfer} (\texttt{Paper.\allowbreak Chapters.\allowbreak Ch10\_\allowbreak RatchetSemigroup}\texttt{.*})} \\
\textbf{Definitions~\ref{def:ch10-sequential-schur}--\ref{def:ratchet-metric-flow}}: Sequential Schur Heights and Primal--Dual Ratchet State and Morphism & \leanpp{def:ch10-sequential-schur}{def:ratchet-metric-flow} & \texttt{RatchetSemigroupoidClosure} & \texttt{contrast\_\allowbreak gram\_\allowbreak cocycle\_\allowbreak assembly} \\
\textbf{Thm.~\ref{thm:ch10-adjoint-annihilation}, Lem.~\ref{lem:ch10-block-schur-transfer}, Thm.~\ref{prop:ch10-ratchet-metric-algebra}, Cor.~\ref{cor:ch10-low-rank-specializations}}: Adjoint Annihilation, Block Schur Transfer, Compositional Closure, and Low-Rank Specializations & \leanpp{thm:ch10-adjoint-annihilation}{cor:ch10-low-rank-specializations} & \texttt{RatchetSemigroupoidClosure} & \texttt{shear\_\allowbreak invariance\_\allowbreak det\_\allowbreak and\_\allowbreak schur}, \texttt{ratchet\_\allowbreak log\_\allowbreak det\_\allowbreak telescope} \\
\addlinespace[4pt]
\multicolumn{4}{@{}>{\raggedright\arraybackslash}p{0.97\textwidth}@{}}{\emph{Chapter~\ref{sec:ratchet-flow-semigroup} (Sections~\ref{sec:rays-to-subspaces-intuition}--\ref{sec:matrix-amgm-cones}): Grassmannian Alignment and Matrix AM--GM} (\texttt{Paper.\allowbreak Chapters.\allowbreak Ch11\_\allowbreak GrassmannianMatrixAMGM}\texttt{.*})} \\
\bottomrule
\end{tabular}
\end{table}

\begin{table}[ht]
\centering
\scriptsize
\setlength{\tabcolsep}{3.5pt}
\renewcommand{\arraystretch}{1.20}
\caption{One-to-one correspondence between monograph statements and primary Lean~4 theorems, Part~III(b) and Part~IV(a): Cone Locking and Cross-Hessian Hinges (Chapters~\ref{sec:hyperbolic-coupled-chapter}--\ref{sec:hinge-optimize}).}
\label{tab:lean-harmonic-part3a}
\label{tab:lean-harmonic-part3b}
\begin{tabular}{@{}>{\raggedright\arraybackslash}p{0.248\textwidth}>{\raggedright\arraybackslash}p{0.118\textwidth}>{\raggedright\arraybackslash}p{0.295\textwidth}>{\raggedright\arraybackslash}p{0.274\textwidth}@{}}
\toprule
Monograph Statement & Page & Lean~4 Module(s) & Primary Lean~4 Theorem(s) \\
\midrule
\multicolumn{4}{@{}>{\raggedright\arraybackslash}p{0.97\textwidth}@{}}{\emph{Chapter~\ref{sec:hyperbolic-coupled-chapter}: Cone Locking --- Hyperbolic Teeth and Saddle Escape} (\texttt{Paper.\allowbreak Chapters.\allowbreak Ch12\_\allowbreak HyperbolicCoupledAlignment}\texttt{.*})} \\
\textbf{Theorems~\ref{thm:ch10-coupled-bonding-holonomy} \& \ref{thm:ch12-holonomy-saddle-escape}}: Coupled Sum--Difference Self-Alignment and Quadratic Holonomy Escape & \leanpp{thm:ch10-coupled-bonding-holonomy}{thm:ch12-holonomy-saddle-escape} & \texttt{CoupledAlignmentHolonomy}, \texttt{OddRank\allowbreak Holonomy\allowbreak Escape} & \texttt{coupledIso\_\allowbreak anti\_\allowbreak alignment\_\allowbreak self\_\allowbreak healing}, \texttt{two\_\allowbreak batch\_\allowbreak discrete\_\allowbreak holonomy\_\allowbreak saddle\_\allowbreak escape}, \texttt{odd\_\allowbreak rank\_\allowbreak skew\_\allowbreak commutator\_\allowbreak det\_\allowbreak zero}, \texttt{three\_\allowbreak batch\_\allowbreak two\_\allowbreak skew\_\allowbreak holonomy\_\allowbreak saddle\_\allowbreak escape} \\
\addlinespace[4pt]
\multicolumn{4}{@{}>{\raggedright\arraybackslash}p{0.97\textwidth}@{}}{\emph{Chapter~\ref{sec:hyperbolic-coupled-chapter} (Sections~\ref{sec:why-unchecked-elevation-fails}--\ref{sec:ratchet-foliations}): Bilateral Cones and Bregman Self-Quenching} (\texttt{Paper.\allowbreak Chapters.\allowbreak Ch13\_\allowbreak BilateralConesBregmanQuenching}\texttt{.*}, \texttt{Paper.\allowbreak Library.\allowbreak RatchetFlow.\allowbreak ConesAndBregman}\texttt{.*})} \\
\bottomrule
\end{tabular}
\end{table}

\begin{table}[ht]
\centering
\scriptsize
\setlength{\tabcolsep}{3.5pt}
\renewcommand{\arraystretch}{1.20}
\caption{One-to-one correspondence between monograph statements and primary Lean~4 theorems, Part~IV(b1): Space--Time Ratchet Morphisms, Pullback Ignition, and Balanced Scale (Chapter~\ref{sec:antilazy-ratchet-metric}).}
\label{tab:lean-harmonic-part4a}
\label{tab:lean-harmonic-part4}
\begin{tabular}{@{}>{\raggedright\arraybackslash}p{0.248\textwidth}>{\raggedright\arraybackslash}p{0.118\textwidth}>{\raggedright\arraybackslash}p{0.295\textwidth}>{\raggedright\arraybackslash}p{0.274\textwidth}@{}}
\toprule
Monograph Statement & Page & Lean~4 Module(s) & Primary Lean~4 Theorem(s) \\
\midrule
\multicolumn{4}{@{}>{\raggedright\arraybackslash}p{0.97\textwidth}@{}}{\emph{Chapter~\ref{sec:antilazy-ratchet-metric}: Space--Time Ratchet Closure} (\texttt{Paper.\allowbreak Chapters.\allowbreak Ch15\_\allowbreak SpacetimeRatchetClosure}\texttt{.*}, \texttt{Paper.\allowbreak Library.\allowbreak CoherentFitting}\texttt{.*})} \\
\textbf{Definition~\ref{def:ch14-outlier-secant-div}}: Markov Outlier Excision and Spatial Ratchet-State Assignment & p.~\pageref{def:ch14-outlier-secant-div} & \texttt{SpacetimeClosure.\allowbreak SpatialRatchetFlow}, \texttt{PillarNecessity.\allowbreak Wavelet\allowbreak Absorbed\allowbreak Ratchet\allowbreak Closure} & \texttt{tailOutliers}, \texttt{waveletDual}, \texttt{waveletOutlierPairing}, \texttt{spatialLayerRatchetCocycle} \\
\bottomrule
\end{tabular}
\end{table}

\begin{table}[ht]
\centering
\scriptsize
\setlength{\tabcolsep}{3.5pt}
\renewcommand{\arraystretch}{1.20}
\caption{One-to-one correspondence between monograph statements and primary Lean~4 theorems, Part~IV(b2): Main Theorems~I--II and Phase-$0$ Contrast Birth (Chapter~\ref{sec:antilazy-ratchet-metric}, cont.).}
\label{tab:lean-harmonic-part4a1}
\begin{tabular}{@{}>{\raggedright\arraybackslash}p{0.248\textwidth}>{\raggedright\arraybackslash}p{0.118\textwidth}>{\raggedright\arraybackslash}p{0.295\textwidth}>{\raggedright\arraybackslash}p{0.274\textwidth}@{}}
\toprule
Monograph Statement & Page & Lean~4 Module(s) & Primary Lean~4 Theorem(s) \\
\midrule
\multicolumn{4}{@{}>{\raggedright\arraybackslash}p{0.97\textwidth}@{}}{\emph{Chapter~\ref{sec:antilazy-ratchet-metric} (cont.): Main Theorems~I--II and Phase-$0$ Contrast Birth} (\texttt{Paper.\allowbreak Chapters.\allowbreak Ch15\_\allowbreak SpacetimeRatchetClosure}\texttt{.*}, \texttt{Paper.\allowbreak Library.\allowbreak CoherentFitting}\texttt{.*})} \\
\textbf{Main Theorem~I (Theorem~\ref{thm:ch15-unfrozen-euler-ratchet})}: Unfrozen Ratchet Closure, $1 : 1$ Co-Evolution, and Sharp $(1 + \Lambda_{\mathrm{goal}})^{-2}$ Boundary & p.~\pageref{thm:ch15-unfrozen-euler-ratchet} & \texttt{UnfrozenEulerRatchetClosure}, \texttt{Paper.\allowbreak Library.\allowbreak RatchetFlow.\allowbreak HyperbolicCoupled.\allowbreak EulerEqualRateCore} & \texttt{two\_\allowbreak layer\_\allowbreak homogeneous\_\allowbreak relu\_\allowbreak euler\_\allowbreak contraction\_\allowbreak and\_\allowbreak equal\_\allowbreak rate\_\allowbreak closure}, \texttt{decoupled\_\allowbreak stencil\_\allowbreak phase1b\_\allowbreak unfrozen\_\allowbreak ratchet\_\allowbreak closure}, \texttt{bounded\_\allowbreak nonhomogeneous\_\allowbreak quadratic\_\allowbreak step\_\allowbreak ceiling\_\allowbreak converse}, \texttt{euler\_\allowbreak imbalance\_\allowbreak contraction\_\allowbreak and\_\allowbreak antipodal\_\allowbreak closure} \\
\bottomrule
\end{tabular}
\end{table}

\begin{table}[ht]
\centering
\scriptsize
\setlength{\tabcolsep}{3.5pt}
\renewcommand{\arraystretch}{1.20}
\caption{One-to-one correspondence between monograph statements and primary Lean~4 theorems, Part~IV(b3): Single-Stencil CE-SGD Closure and Mini-Batch Bridges (Chapter~\ref{sec:antilazy-ratchet-metric}, cont.).}
\label{tab:lean-harmonic-part4a1b}
\begin{tabular}{@{}>{\raggedright\arraybackslash}p{0.248\textwidth}>{\raggedright\arraybackslash}p{0.118\textwidth}>{\raggedright\arraybackslash}p{0.295\textwidth}>{\raggedright\arraybackslash}p{0.274\textwidth}@{}}
\toprule
Monograph Statement & Page & Lean~4 Module(s) & Primary Lean~4 Theorem(s) \\
\midrule
\multicolumn{4}{@{}>{\raggedright\arraybackslash}p{0.97\textwidth}@{}}{\emph{Chapter~\ref{sec:antilazy-ratchet-metric} (cont.): Single-Stencil Closure and Mini-Batch Bridges} (\texttt{Paper.\allowbreak Chapters.\allowbreak Ch15\_\allowbreak SpacetimeRatchetClosure}\texttt{.*}, \texttt{Paper.\allowbreak Chapters.\allowbreak Ch16\_\allowbreak RatchetEnclosure}\texttt{.*}, \texttt{Paper.\allowbreak Library.\allowbreak CoherentFitting}\texttt{.*})} \\
\bottomrule
\end{tabular}
\end{table}

\begin{table}[ht]
\centering
\scriptsize
\setlength{\tabcolsep}{3.5pt}
\renewcommand{\arraystretch}{1.11}
\caption{One-to-one correspondence between monograph statements and primary Lean~4 theorems, Part~IV(c1): Ratchet Enclosure (Chapter~\ref{sec:ratchet-enclosure-chapter}).}
\label{tab:lean-harmonic-part4a2}
\begin{tabular}{@{}>{\raggedright\arraybackslash}p{0.248\textwidth}>{\raggedright\arraybackslash}p{0.118\textwidth}>{\raggedright\arraybackslash}p{0.295\textwidth}>{\raggedright\arraybackslash}p{0.274\textwidth}@{}}
\toprule
Monograph Statement & Page & Lean~4 Module(s) & Primary Lean~4 Theorem(s) \\
\midrule
\multicolumn{4}{@{}>{\raggedright\arraybackslash}p{0.97\textwidth}@{}}{\emph{Chapter~\ref{sec:ratchet-enclosure-chapter}: Ratchet Enclosure} (\texttt{Paper.\allowbreak Chapters.\allowbreak Ch16\_\allowbreak RatchetEnclosure}\texttt{.*}, \texttt{Paper.\allowbreak Library.\allowbreak CoherentFitting.\allowbreak RatchetEnclosure}\texttt{.*})} \\
\bottomrule
\end{tabular}
\end{table}

\begin{table}[ht]
\centering
\scriptsize
\setlength{\tabcolsep}{3.5pt}
\renewcommand{\arraystretch}{1.20}
\caption{One-to-one correspondence between monograph statements and primary Lean~4 theorems, Part~IV(c2): Dimensional Collapse (Chapter~\ref{sec:dimensional-collapse}).}
\label{tab:lean-harmonic-part4a2b}
\begin{tabular}{@{}>{\raggedright\arraybackslash}p{0.248\textwidth}>{\raggedright\arraybackslash}p{0.118\textwidth}>{\raggedright\arraybackslash}p{0.295\textwidth}>{\raggedright\arraybackslash}p{0.274\textwidth}@{}}
\toprule
Monograph Statement & Page & Lean~4 Module(s) & Primary Lean~4 Theorem(s) \\
\midrule
\multicolumn{4}{@{}>{\raggedright\arraybackslash}p{0.97\textwidth}@{}}{\emph{Chapter~\ref{sec:dimensional-collapse}: Dimensional Collapse} (\texttt{Paper.\allowbreak Chapters.\allowbreak Ch16b\_\allowbreak DimensionalCollapse}\texttt{.*})} \\
\textbf{Prop.~\ref{prop:ch17-macro-valley-count}, Lem.~\ref{lem:ch17-macro-valley-concentration}, Thm.~\ref{thm:ch17-cylindrical-collapse}, Cor.~\ref{cor:ch17-pure-transverse-depth}, Prop.~\ref{prop:ch17-multifactor-ambient-collapse}}: Ambient Dimensional Collapse onto Uncut Macro-Valleys & \leanpp{prop:ch17-macro-valley-count}{prop:ch17-multifactor-ambient-collapse} & \texttt{Paper.\allowbreak Chapters.\allowbreak Ch16b\_\allowbreak DimensionalCollapse.\allowbreak CylindricalCollapse} & \texttt{cylindrical\_\allowbreak cell\_\allowbreak packing\_\allowbreak and\_\allowbreak ambient\_\allowbreak collapse}, \texttt{log\_\allowbreak dim\_\allowbreak perron\_\allowbreak depth\_\allowbreak contraction}, \texttt{chernoff\_\allowbreak balanced\_\allowbreak cell\_\allowbreak coverage}, \texttt{cylindrical\_\allowbreak ratchet\_\allowbreak enclosure} \\
\bottomrule
\end{tabular}
\end{table}

\begin{table}[ht]
\centering
\scriptsize
\setlength{\tabcolsep}{3.5pt}
\renewcommand{\arraystretch}{1.20}
\caption{One-to-one correspondence between monograph statements and primary Lean~4 theorems, Part~IV(d): Sufficiency and Failure Witnesses (Chapter~\ref{sec:necessity-sufficiency}).}
\label{tab:lean-harmonic-part4a3}
\begin{tabular}{@{}>{\raggedright\arraybackslash}p{0.248\textwidth}>{\raggedright\arraybackslash}p{0.118\textwidth}>{\raggedright\arraybackslash}p{0.295\textwidth}>{\raggedright\arraybackslash}p{0.274\textwidth}@{}}
\toprule
Monograph Statement & Page & Lean~4 Module(s) & Primary Lean~4 Theorem(s) \\
\midrule
\multicolumn{4}{@{}>{\raggedright\arraybackslash}p{0.97\textwidth}@{}}{\emph{Chapter~\ref{sec:necessity-sufficiency}: Sufficiency and Failure Witnesses} (\texttt{Paper.\allowbreak Chapters.\allowbreak Ch17\_\allowbreak NecessitySufficiency}\texttt{.*}, \texttt{Paper.\allowbreak Library.\allowbreak CoherentFitting}\texttt{.*})} \\
\textbf{Theorem~\ref{thm:ch18-dlap-coherence-law} \& Proposition~\ref{prop:ch10-memorization-nontransfer}}: Data-Laplacian Continuous Phase Law and Spike-Memorization Converse & \leanpp{thm:ch18-dlap-coherence-law}{prop:ch10-memorization-nontransfer} & \texttt{DataLaplacianNecessity}, \texttt{RatchetEnclosure.\allowbreak NetFree\allowbreak Valley\allowbreak Test\allowbreak Generalization}, \texttt{SpacetimeClosure.\allowbreak SpatialRatchetFlow} & \texttt{general\_\allowbreak bias\_\allowbreak idiosyncratic\_\allowbreak memorization\_\allowbreak non\_\allowbreak transfer}, \texttt{localized\_\allowbreak kernel\_\allowbreak spike\_\allowbreak memorization\_\allowbreak non\_\allowbreak transfer}, \texttt{finite\_\allowbreak cutoff\_\allowbreak spike\_\allowbreak memorization\_\allowbreak witness}, \texttt{OrderKJet\allowbreak MotherWavelet.\allowbreak spatial\_\allowbreak laplacian\_\allowbreak smoothness\_\allowbreak continuous\_\allowbreak law} \\
\bottomrule
\end{tabular}
\end{table}

\begin{table}[ht]
\centering
\scriptsize
\setlength{\tabcolsep}{3.5pt}
\renewcommand{\arraystretch}{1.20}
\caption{One-to-one correspondence between monograph statements and primary Lean~4 theorems, Book~II(a): Cochain Calculus and Carry--Holonomy Duality (Chapter~\ref{sec:contagion-infinity}).}
\label{tab:lean-harmonic-part4d}
\label{tab:lean-harmonic-part4c}
\begin{tabular}{@{}>{\raggedright\arraybackslash}p{0.248\textwidth}>{\raggedright\arraybackslash}p{0.118\textwidth}>{\raggedright\arraybackslash}p{0.295\textwidth}>{\raggedright\arraybackslash}p{0.274\textwidth}@{}}
\toprule
Monograph Statement & Page & Lean~4 Module(s) & Primary Lean~4 Theorem(s) \\
\midrule
\multicolumn{4}{@{}>{\raggedright\arraybackslash}p{0.97\textwidth}@{}}{\emph{Chapter~\ref{sec:contagion-infinity}: Cochain Calculus and Carry--Holonomy Duality} (\texttt{Paper.\allowbreak Chapters.\allowbreak Ch18\_\allowbreak LimitPurgedCalculus}\texttt{.*}, \texttt{Paper.\allowbreak Library.\allowbreak LimitPurged}\texttt{.*})} \\
\textbf{Theorem~\ref{thm:part5-carry-cochain-algebra}}: Step-$2$ Carry Cochain Group, Cup-Product Split, and Abelianization Kernel (over any commutative ring) & p.~\pageref{thm:part5-carry-cochain-algebra} & \texttt{CarryCochainAlgebra} & \texttt{carryMul\_\allowbreak assoc}, \texttt{discrete\_\allowbreak leibniz\_\allowbreak coboundary}, \texttt{carryPath\_\allowbreak eq\_\allowbreak aw\_\allowbreak cup}, \texttt{carryPath\_\allowbreak snd\_\allowbreak sym\_\allowbreak skew\_\allowbreak split}, \texttt{carry\_\allowbreak commutator\_\allowbreak eq\_\allowbreak two\_\allowbreak skewCup}, \texttt{abelianize\_\allowbreak carryMul}, \texttt{noncomm\_\allowbreak witness\_\allowbreak over\_\allowbreak Q} \\
\bottomrule
\end{tabular}
\end{table}

\begin{table}[ht]
\centering
\scriptsize
\setlength{\tabcolsep}{3.5pt}
\renewcommand{\arraystretch}{1.20}
\caption{One-to-one correspondence between monograph statements and primary Lean~4 theorems, Book~II(b): Finite Operating Polytopes and Ordered-Field Scale-Native Analysis (Chapters~\ref{sec:finite-operating-windows}--\ref{sec:part5-scale-native-positioning}).}
\label{tab:lean-harmonic-part4d2}
\begin{tabular}{@{}>{\raggedright\arraybackslash}p{0.248\textwidth}>{\raggedright\arraybackslash}p{0.118\textwidth}>{\raggedright\arraybackslash}p{0.295\textwidth}>{\raggedright\arraybackslash}p{0.274\textwidth}@{}}
\toprule
Monograph Statement & Page & Lean~4 Module(s) & Primary Lean~4 Theorem(s) \\
\midrule
\multicolumn{4}{@{}>{\raggedright\arraybackslash}p{0.97\textwidth}@{}}{\emph{Chapter~\ref{sec:finite-operating-windows}: Finite Operating Polytopes} (\texttt{Paper.\allowbreak Chapters.\allowbreak Ch18\_\allowbreak LimitPurgedCalculus}\texttt{.*}, \texttt{Paper.\allowbreak Library.\allowbreak LimitPurged}\texttt{.*})} \\
\textbf{Theorem~\ref{thm:5-1-contagion} \& Corollary~\ref{cor:dyadic-witness}}: Multi-Invariant Scaling Rigidity, Polarity Cycles, and One-Bit Dyadic Witness & \leanpp{thm:5-1-contagion}{cor:dyadic-witness} & \texttt{TropicalOperatingPolytopes}, \texttt{ScalingRigidityQuarantine}, \texttt{Paper.\allowbreak Library.\allowbreak LimitPurged.\allowbreak PolarityCycleRigidity}, \texttt{DyadicScalingWindow} & \texttt{farkas\_\allowbreak infeasibility\_\allowbreak of\_\allowbreak dual\_\allowbreak cycle}, \texttt{multi\_\allowbreak invariant\_\allowbreak scaling\_\allowbreak rigidity\_\allowbreak and\_\allowbreak holonomy}, \texttt{dimensionless\_\allowbreak cut\_\allowbreak quarantine\_\allowbreak iff}, \texttt{general\_\allowbreak dim\_\allowbreak kernel\_\allowbreak ray\_\allowbreak scaling\_\allowbreak cone\_\allowbreak iff} \\
\bottomrule
\end{tabular}
\end{table}

\begin{table}[ht]
\centering
\scriptsize
\setlength{\tabcolsep}{3.5pt}
\renewcommand{\arraystretch}{1.20}
\caption{One-to-one correspondence between monograph statements and primary Lean~4 theorems, Appendix~\ref{app:proofs}(a): Supporting Technical Lemmas (Lemmas~\ref{thm:ch10-schur-active-coercivity}--\ref{thm:ch10-zero-tube-lono-discharge}).}
\label{tab:lean-harmonic-part4e}
\label{tab:lean-harmonic-part4f}
\label{tab:lean-harmonic-part4g}
\begin{tabular}{@{}>{\raggedright\arraybackslash}p{0.26\textwidth}>{\raggedright\arraybackslash}p{0.065\textwidth}>{\raggedright\arraybackslash}p{0.305\textwidth}>{\raggedright\arraybackslash}p{0.295\textwidth}@{}}
\toprule
Supporting Lemma (Appendix~\ref{app:proofs}) & Page & Lean~4 Module(s) & Primary Lean~4 Theorem(s) \\
\midrule
\multicolumn{4}{@{}>{\raggedright\arraybackslash}p{0.97\textwidth}@{}}{\emph{Part~III Supporting Lemmas (I)} (\texttt{Paper.\allowbreak Chapters.\allowbreak AppA\_\allowbreak SupportingLemmas}\texttt{.*})} \\
\textbf{Lemma~\ref{thm:ch10-schur-active-coercivity}}: Block-Borel Schur Annihilation and Active-Shell Coercivity & p.~\pageref{thm:ch10-schur-active-coercivity} & \texttt{BlockBorelSchurCoercivity} & \texttt{multi\_\allowbreak stage\_\allowbreak simultaneous\_\allowbreak ratchet\_\allowbreak growth}, \texttt{active\_\allowbreak laplacian\_\allowbreak shell\_\allowbreak underparam\_\allowbreak descent} \\
\addlinespace[4pt]
\multicolumn{4}{@{}>{\raggedright\arraybackslash}p{0.97\textwidth}@{}}{\emph{Part~III--IV Supporting Lemmas (II)} (\texttt{Paper.\allowbreak Chapters.\allowbreak AppA\_\allowbreak SupportingLemmas}\texttt{.*}, \texttt{Paper.\allowbreak Library.\allowbreak CoherentFitting.\allowbreak SpectralAndHinges}\texttt{.*})} \\
\textbf{Lemma~\ref{prop:ch10-contrast-dichotomy}}: Contrast Nullspace and Sibling Polarization & p.~\pageref{prop:ch10-contrast-dichotomy} & \texttt{NonlinearitySelfBoost} & \texttt{exact\_\allowbreak polarization\_\allowbreak decoupling} \\
\textbf{Lemma~\ref{prop:ch10-energy-ceiling-and-dissipation}}: Loss-Energy Ceiling and Dissipation Floor & p.~\pageref{prop:ch10-energy-ceiling-and-dissipation} & \texttt{NonlinearitySelfBoost} & \texttt{global\_\allowbreak energy\_\allowbreak ceiling}, \texttt{finite\_\allowbreak step\_\allowbreak dissipation\_\allowbreak floor} \\
\bottomrule
\end{tabular}
\end{table}

\begin{table}[ht]
\centering
\scriptsize
\setlength{\tabcolsep}{3.5pt}
\renewcommand{\arraystretch}{1.20}
\caption{One-to-one correspondence between monograph statements and primary Lean~4 theorems, Appendix~\ref{app:proofs}(b): Finite-Scale Epoch-Holonomy, Affine-Schur, Anisotropic Macro-Valley, Abel-Wavelet, and Parity-Breakout Pillar Modules.}
\label{tab:lean-harmonic-pillars}
\begin{tabular}{@{}>{\raggedright\arraybackslash}p{0.248\textwidth}>{\raggedright\arraybackslash}p{0.118\textwidth}>{\raggedright\arraybackslash}p{0.295\textwidth}>{\raggedright\arraybackslash}p{0.274\textwidth}@{}}
\toprule
Monograph Pillar (Parts~II, IV) & Page & Lean~4 Module(s) & Primary Lean~4 Theorem(s) \\
\midrule
\multicolumn{4}{@{}>{\raggedright\arraybackslash}p{0.97\textwidth}@{}}{\emph{Theorem~\ref{thm:ch10-autonomous-m2-cesgd} \& Corollary~\ref{cor:ch16-end-to-end-ratchet}: modular 5-stage Lean verification across Phases~I--II, affine Schur, and epoch holonomy}} \\
\textbf{Thm.~\ref{thm:ch10-autonomous-m2-cesgd}\textup{(2)} (Epoch Holonomy)}: Deterministic Without-Replacement Epoch Descent & p.~\pageref{thm:ch10-autonomous-m2-cesgd} & \texttt{Paper.\allowbreak Library.\allowbreak CoherentFitting.\allowbreak RatchetEnclosure.\allowbreak MinibatchHolonomy.\allowbreak Deterministic\allowbreak Epoch\allowbreak Holonomy\allowbreak Descent} & \texttt{epoch\_\allowbreak macro\_\allowbreak step\_\allowbreak commutator\_\allowbreak identity}, \texttt{deterministic\_\allowbreak epoch\_\allowbreak bregmanMarginLoss\_\allowbreak arrival}, \texttt{witness\_\allowbreak eight\_\allowbreak sample\_\allowbreak two\_\allowbreak batch\_\allowbreak epoch\_\allowbreak arrival} \\
\textbf{Thm.~\ref{thm:ch10-autonomous-m2-cesgd}\textup{(1)} (Phase~I Cone Entry)}: Stage-by-Stage SPD Drift and Loewner Cone Entry & p.~\pageref{thm:ch10-autonomous-m2-cesgd} & \texttt{Paper.\allowbreak Library.\allowbreak CoherentFitting.\allowbreak RatchetEnclosure.\allowbreak MinibatchHolonomy.\allowbreak PhaseOneSPDDriftLoewner} & \texttt{loewner\_\allowbreak matrix\_\allowbreak perturbation\_\allowbreak sigma\_\allowbreak min}, \texttt{phase1\_\allowbreak stage\_\allowbreak by\_\allowbreak stage\_\allowbreak spd\_\allowbreak drift\_\allowbreak cone\_\allowbreak entry} \\
\bottomrule
\end{tabular}
\end{table}

\clearpage
\subsection{Companion Library Modules}
\label{app:lean-companion-tables}

Tables~\ref{tab:lean-companion-parts1-2}--\ref{tab:lean-harmonic-part4b} catalog the $38$ additional machine-checked companion theorem entries (across $32$ library modules) retained in the standalone Lean~4 package \texttt{Paper} whose prose expositions are deferred to companion notes to keep the monograph focused on the main Ratchet trunk. None of these modules are counted among the $76$ monograph statement groups in Section~\ref{app:lean-tables}, and every declaration is verified with zero \texttt{sorry} from the standard foundational axioms summarized in Section~\ref{app:lean-architecture}.

\begin{table}[ht]
\centering
\scriptsize
\setlength{\tabcolsep}{3.5pt}
\renewcommand{\arraystretch}{1.20}
\caption{Standalone companion theorem entries in \texttt{Paper}, Parts~I--II (Chapters~\ref{sec:jet-algebra}--\ref{sec:ch2} and unnumbered \texttt{Ch05\_InfoGeoDuality}; $16$ entries).}
\label{tab:lean-companion-parts1-2}
\begin{tabular}{@{}>{\raggedright\arraybackslash}p{0.27\textwidth}>{\raggedright\arraybackslash}p{0.34\textwidth}>{\raggedright\arraybackslash}p{0.34\textwidth}@{}}
\toprule
Companion Topic & Namespace / Module(s) & Primary Verified Lean~4 Theorem(s) \\
\midrule
\multicolumn{3}{@{}>{\raggedright\arraybackslash}p{0.97\textwidth}@{}}{\emph{Chapter~\ref{sec:jet-algebra}: Discrete Jet Algebra} (\texttt{Paper.\allowbreak Chapters.\allowbreak Ch02\_\allowbreak SecondJetAlgebra}\texttt{.*})} \\
\textbf{Stage Transition}: Finite-Time Stage Transition & \texttt{FiniteTimeStageTransition} & \texttt{finite\_\allowbreak time\_\allowbreak partB\_\allowbreak to\_\allowbreak partA\_\allowbreak transition} \\
\addlinespace[4pt]
\multicolumn{3}{@{}>{\raggedright\arraybackslash}p{0.97\textwidth}@{}}{\emph{Chapter~\ref{sec:singular-filtration}: Metric Birth --- Intrinsic Jet Filtrations} (\texttt{Paper.\allowbreak Chapters.\allowbreak Ch03\_\allowbreak SingularFiltration}\texttt{.*})} \\
\textbf{Pitchfork Form}: Discrete Pitchfork Normal Form & \texttt{PitchforkNormalForm} & \texttt{pitchfork\_\allowbreak normal\_\allowbreak form\_\allowbreak gd} \\
\addlinespace[4pt]
\multicolumn{3}{@{}>{\raggedright\arraybackslash}p{0.97\textwidth}@{}}{\emph{Chapter~\ref{sec:singular-filtration} (Section~\ref{sec:coupling}): Multidimensional Rank Birth} (\texttt{Paper.\allowbreak Chapters.\allowbreak Ch04\_\allowbreak ThirdJetCascades}\texttt{.*})} \\
\textbf{Metric Birth}: Metric Birth Equation & \texttt{MetricBirthStabilization} & \texttt{metric\_\allowbreak birth\_\allowbreak equation} \\
\textbf{Multidim.\ Rank Birth}: Multidimensional Rank Birth & \texttt{MultidimRankBirth}, \texttt{MetricBirthStabilization} & \texttt{multidim\_\allowbreak finite\_\allowbreak t\_\allowbreak rank\_\allowbreak birth}, \texttt{saddle\_\allowbreak birth\_\allowbreak and\_\allowbreak K2\_\allowbreak inert}, \texttt{full\_\allowbreak hessian\_\allowbreak directional\_\allowbreak derivative} \\
\textbf{3-Jet Cascade}: Third-Jet Cascade Decomposition & \texttt{ThirdJetCascadeFaaDiBruno} & \texttt{third\_\allowbreak jet\_\allowbreak associativity\_\allowbreak cascade\_\allowbreak and\_\allowbreak selection}, \texttt{depth\_\allowbreak L\_\allowbreak third\_\allowbreak jet\_\allowbreak cascade\_\allowbreak decomposition} \\
\textbf{Discrete 3rd FdB}: Discrete Third-Order Fa\`a di Bruno & \texttt{ThirdJetCascadeFaaDiBruno} & \texttt{discrete\_\allowbreak third\_\allowbreak order\_\allowbreak faa\_\allowbreak di\_\allowbreak bruno}, \texttt{unconditional\_\allowbreak discrete\_\allowbreak third\_\allowbreak order\_\allowbreak faa\_\allowbreak di\_\allowbreak bruno} \\
\addlinespace[4pt]
\multicolumn{3}{@{}>{\raggedright\arraybackslash}p{0.97\textwidth}@{}}{\emph{Companion Library: Information Geometry on Jet Spaces} (\texttt{Paper.\allowbreak Chapters.\allowbreak Ch05\_\allowbreak InfoGeoDuality}\texttt{.*})} \\
\textbf{Info.\ Geo.\ Pullback}: Information-Geometric Specialization of Jet Geometry & \texttt{InfoGeoPullback} & \texttt{exp\_\allowbreak family\_\allowbreak kl\_\allowbreak jet\_\allowbreak specialization}, \texttt{amari\_\allowbreak info\_\allowbreak geo\_\allowbreak pullback} \\
\textbf{Singular Dual Conn.}: Singular Dual Connections & \texttt{SingularDualConnections} & \texttt{polarized\_\allowbreak dual\_\allowbreak connection\_\allowbreak identity}, \texttt{connection\_\allowbreak invariance\_\allowbreak and\_\allowbreak exact\_\allowbreak boundary}, \texttt{radical\_\allowbreak christoffel\_\allowbreak equals\_\allowbreak schur\_\allowbreak shift} \\
\addlinespace[4pt]
\multicolumn{3}{@{}>{\raggedright\arraybackslash}p{0.97\textwidth}@{}}{\emph{Chapter~\ref{sec:ch2}: Jet Mother Wavelets} (\texttt{Paper.\allowbreak Chapters.\allowbreak Ch07\_\allowbreak MotherWavelets}\texttt{.*})} \\
\textbf{Symm.\ Vanishing}: First-Order Symmetric Vanishing & \texttt{SymmetricVanishingQuartic} & \texttt{first\_\allowbreak order\_\allowbreak symmetric\_\allowbreak vanishing} \\
\textbf{Quartic Truncation}: Quartic Truncation Accuracy & \texttt{SymmetricVanishingQuartic} & \texttt{quartic\_\allowbreak squared\_\allowbreak truncation\_\allowbreak and\_\allowbreak converse} \\
\textbf{Hyperbolic 2-Jet Wavelet}: Hyperbolic Second-Jet Wavelets & \texttt{TanhSecondJetWavelet} & \texttt{tanh\_\allowbreak second\_\allowbreak jet\_\allowbreak mother\_\allowbreak wavelet} \\
\textbf{ReLU Hat Wavelets}: Piecewise-Linear Hat Wavelets & \texttt{ReluWaveletsDirichletH1} & \texttt{relu\_\allowbreak kink\_\allowbreak haar\_\allowbreak and\_\allowbreak hat\_\allowbreak wavelets} \\
\textbf{Dirichlet Orthogonality}: Dirichlet Wavelet Orthogonality & \texttt{ReluWaveletsDirichletH1} & \texttt{dirichlet\_\allowbreak h1\_\allowbreak orthogonality} \\
\textbf{ReLU Oblique Coupling}: Piecewise-Linear Oblique Coupling & \texttt{ReluObliqueCurvatureLeak} & \texttt{oblique\_\allowbreak mixed\_\allowbreak hessian\_\allowbreak curvature\_\allowbreak leak} \\
\textbf{Oblique Dichotomy}: Smooth Oblique Activation Dichotomy & \texttt{TanhObliqueDichotomy} & \texttt{tanh\_\allowbreak oblique\_\allowbreak leak\_\allowbreak and\_\allowbreak activation\_\allowbreak dichotomy} \\
\addlinespace[4pt]
\multicolumn{3}{@{}>{\raggedright\arraybackslash}p{0.97\textwidth}@{}}{\emph{Chapter~\ref{sec:ch2} (Section~\ref{sec:ch3}): Redundancy Uncertainty} (\texttt{Paper.\allowbreak Chapters.\allowbreak Ch08\_\allowbreak Uncertainty}\texttt{.*})} \\
\textbf{Bernstein--Dirichlet Gate}: Neural Bernstein--Dirichlet High-Frequency Exclusion & \texttt{BernsteinDirichletGate} & \texttt{neural\_\allowbreak bernstein\_\allowbreak dirichlet\_\allowbreak gate}, \texttt{zero\_\allowbreak second\_\allowbreak diff\_\allowbreak bernstein\_\allowbreak dirichlet\_\allowbreak gate} \\
\bottomrule
\end{tabular}
\end{table}

\begin{table}[ht]
\centering
\scriptsize
\setlength{\tabcolsep}{3.5pt}
\renewcommand{\arraystretch}{1.20}
\caption{Standalone companion theorem entries in \texttt{Paper}, Parts~III--IV ($8$ entries).}
\label{tab:lean-companion-parts3-4}
\begin{tabular}{@{}>{\raggedright\arraybackslash}p{0.27\textwidth}>{\raggedright\arraybackslash}p{0.34\textwidth}>{\raggedright\arraybackslash}p{0.34\textwidth}@{}}
\toprule
Companion Topic & Namespace / Module(s) & Primary Verified Lean~4 Theorem(s) \\
\midrule
\multicolumn{3}{@{}>{\raggedright\arraybackslash}p{0.97\textwidth}@{}}{\emph{Chapter~\ref{sec:ratchet-flow-semigroup}: Ratchet Flow} (\texttt{Paper.\allowbreak Chapters.\allowbreak Ch10\_\allowbreak RatchetSemigroup}\texttt{.*})} \\
\textbf{Dinh Shear}: Dinh-Invariant Shear Elevation Law & \texttt{DinhInvariantShearElevation} & \texttt{dinh\_\allowbreak invariant\_\allowbreak interface\_\allowbreak mean\_\allowbreak variance\_\allowbreak law} \\
\addlinespace[4pt]
\multicolumn{3}{@{}>{\raggedright\arraybackslash}p{0.97\textwidth}@{}}{\emph{Chapter~\ref{sec:hyperbolic-coupled-chapter}: Cone Locking} (\texttt{Paper.\allowbreak Chapters.\allowbreak Ch12\_\allowbreak HyperbolicCoupledAlignment}\texttt{.*})} \\
\textbf{Dual Schur Boost}: Biorthogonal Hyperbolic Sum--Difference Contraction & \texttt{HyperbolicSumDifference} & \texttt{dual\_\allowbreak schur\_\allowbreak coordinates\_\allowbreak and\_\allowbreak discrete\_\allowbreak hyperbolic\_\allowbreak boost} \\
\addlinespace[4pt]
\multicolumn{3}{@{}>{\raggedright\arraybackslash}p{0.97\textwidth}@{}}{\emph{Chapter~\ref{sec:hinge-optimize}: Cross-Hessian Hinges} (\texttt{Paper.\allowbreak Chapters.\allowbreak Ch14\_\allowbreak CrossHessianSpectralDepth}\texttt{.*})} \\
\textbf{Four-Quadrant Filter}: Four-Quadrant Filter Law & \texttt{FourQuadrantFilter} & \texttt{four\_\allowbreak quadrant\_\allowbreak dual\_\allowbreak frequency\_\allowbreak filter} \\
\textbf{Spectrogram Dichotomy}: Spectrogram Staircase Dichotomy & \texttt{SpectrogramStaircaseDichotomy}, \texttt{RandomLabelDichotomy} & \texttt{spectrogram\_\allowbreak staircase\_\allowbreak vs\_\allowbreak corner\_\allowbreak dichotomy}, \texttt{random\_\allowbreak label\_\allowbreak expected\_\allowbreak coarse\_\allowbreak and\_\allowbreak memorization\_\allowbreak energy}, \texttt{random\_\allowbreak label\_\allowbreak all\_\allowbreak step\_\allowbreak unseen\_\allowbreak test\_\allowbreak ce\_\allowbreak loss\_\allowbreak ge\_\allowbreak log\_\allowbreak card} \\
\textbf{Fixed-Kernel No-Go}: Fixed-Kernel and Partition No-Go & \texttt{OrbitEquivarianceNoGo} & \texttt{linear\_\allowbreak fixed\_\allowbreak kernel\_\allowbreak nogo}, \texttt{disjoint\_\allowbreak partition\_\allowbreak tradeoff} \\
\textbf{Orbit Equivariance}: Chain-Rule Equivariance and Quotient-Tube Compression & \texttt{OrbitEquivarianceNoGo} & \texttt{macro\_\allowbreak orbit\_\allowbreak equivariance} \\
\textbf{Sensitivity Ratio}: Multilayer Sensitivity Ratio Law & \texttt{MultilayerSensitivityRatio} & \texttt{vanilla\_\allowbreak multilayer\_\allowbreak one\_\allowbreak step\_\allowbreak ratio}, \texttt{vanilla\_\allowbreak multilayer\_\allowbreak trajectory\_\allowbreak ratio}, \texttt{discharged\_\allowbreak multilayer\_\allowbreak rr\_\allowbreak ratio}, \texttt{mislabeled\_\allowbreak private\_\allowbreak rr\_\allowbreak ratio}, \texttt{discharged\_\allowbreak m2\_\allowbreak valley\_\allowbreak rotating\_\allowbreak rr\_\allowbreak ratio} \\
\addlinespace[4pt]
\multicolumn{3}{@{}>{\raggedright\arraybackslash}p{0.97\textwidth}@{}}{\emph{Chapter~\ref{sec:necessity-sufficiency}: Sufficiency and Failure Witnesses} (\texttt{Paper.\allowbreak Chapters.\allowbreak Ch17\_\allowbreak NecessitySufficiency}\texttt{.*}, \texttt{Paper.\allowbreak Library.\allowbreak CoherentFitting}\texttt{.*})} \\
\textbf{Cluster Eigenspace}: Balanced $C$-Class $\lambda_C(L_{\mathrm{sym}})$ Cluster Eigenspace Coherence & \texttt{DataLaplacianNecessity}, \texttt{SpacetimeClosure.\allowbreak SpatialRatchetFlow} & \texttt{multivalley\_\allowbreak cluster\_\allowbreak eigenspace\_\allowbreak lower\_\allowbreak bound}, \texttt{multivalley\_\allowbreak weighted\_\allowbreak cluster\_\allowbreak eigenspace\_\allowbreak lower\_\allowbreak bound} \\
\bottomrule
\end{tabular}
\end{table}

\begin{table}[ht]
\centering
\scriptsize
\setlength{\tabcolsep}{3.5pt}
\renewcommand{\arraystretch}{1.20}
\caption{Standalone companion theorem entries in \texttt{Paper}, Appendix~\ref{app:proofs}~(I): Gram Parity, Jet Cascades, Affine Euler Work, and Riccati Focusing Splits ($7$ entries).}
\label{tab:lean-companion-appa1}
\begin{tabular}{@{}>{\raggedright\arraybackslash}p{0.27\textwidth}>{\raggedright\arraybackslash}p{0.34\textwidth}>{\raggedright\arraybackslash}p{0.34\textwidth}@{}}
\toprule
Companion Topic & Namespace / Module(s) & Primary Verified Lean~4 Theorem(s) \\
\midrule
\multicolumn{3}{@{}>{\raggedright\arraybackslash}p{0.97\textwidth}@{}}{\emph{Part~III Supporting Lemmas (I)} (\texttt{Paper.\allowbreak Chapters.\allowbreak AppA\_\allowbreak SupportingLemmas}\texttt{.*})} \\
\textbf{Gram Parity Ceiling}: Two-Ray Gram Parity Ceiling & \texttt{MarginLockStepGramParity} & \texttt{two\_\allowbreak class\_\allowbreak gram\_\allowbreak ceiling\_\allowbreak and\_\allowbreak parity\_\allowbreak jet\_\allowbreak dichotomy} \\
\textbf{Gram Three-Term Split}: Three-Term Gram Decomposition & \texttt{MarginLockStepGramParity} & \texttt{two\_\allowbreak class\_\allowbreak gram\_\allowbreak three\_\allowbreak term\_\allowbreak split\_\allowbreak and\_\allowbreak dilution} \\
\textbf{Multilayer Jet Cascade}: Multilayer $2$-Jet and $3$-Jet Cascade Budgets & \texttt{MultilayerJetCascade} & \texttt{multilayer\_\allowbreak jet\_\allowbreak cascade\_\allowbreak and\_\allowbreak architectures} \\
\textbf{Margin Lock-Step}: Margin-Forced Gain Lock-Step & \texttt{MarginLockStepGramParity} & \texttt{margin\_\allowbreak forced\_\allowbreak gain\_\allowbreak floor\_\allowbreak and\_\allowbreak lockstep} \\
\textbf{Affine Euler Work}: Universal Affine Euler Work and Bias Centering & \texttt{AffineEulerBiasCentering} & \texttt{universal\_\allowbreak adjacent\_\allowbreak affine\_\allowbreak layers\_\allowbreak euler\_\allowbreak defect\_\allowbreak identity}, \texttt{homogeneous\_\allowbreak adjacent\_\allowbreak minibatch\_\allowbreak sgd\_\allowbreak lockstep\_\allowbreak bound}, \texttt{readout\_\allowbreak zerosum\_\allowbreak and\_\allowbreak bias\_\allowbreak centering\_\allowbreak break\_\allowbreak chosaul\_\allowbreak dc\_\allowbreak wall}, \texttt{bias\_\allowbreak free\_\allowbreak chosaul\_\allowbreak common\_\allowbreak mode\_\allowbreak collinearity} \\
\textbf{Borel--Sylvester \& Riccati}: Block-Borel Sylvester and Trace--Strain--Skew Splits & \texttt{BorelSylvesterTraceSkew} & \texttt{borelSylvester\_\allowbreak triad\_\allowbreak exact\_\allowbreak evolution}, \texttt{velocity\_\allowbreak pythagoras\_\allowbreak and\_\allowbreak sq\_\allowbreak trace}, \texttt{discrete\_\allowbreak riccati\_\allowbreak focusing\_\allowbreak arrival} \\
\textbf{Orthogonal Four-Tensor Splits}: $O(n)$-Orthogonal Four-Tensor and Coherent--Private Splits & \texttt{OrthogonalFourTensorBlockSplit} & \texttt{fourTensor\_\allowbreak orthogonal\_\allowbreak pythagoras}, \texttt{blockSymMat\_\allowbreak five\_\allowbreak way\_\allowbreak orthogonal\_\allowbreak pythagoras} \\
\bottomrule
\end{tabular}
\end{table}

\begin{table}[ht]
\centering
\scriptsize
\setlength{\tabcolsep}{3.5pt}
\renewcommand{\arraystretch}{1.20}
\caption{Standalone companion theorem entries in \texttt{Paper}, Appendix~\ref{app:proofs}~(II): Nonlinearity Floors, Holonomy Carry, Kurtosis Freezing, and Diagonal Blindness ($7$ entries).}
\label{tab:lean-harmonic-part4b}
\begin{tabular}{@{}>{\raggedright\arraybackslash}p{0.27\textwidth}>{\raggedright\arraybackslash}p{0.34\textwidth}>{\raggedright\arraybackslash}p{0.34\textwidth}@{}}
\toprule
Companion Topic & Namespace / Module(s) & Primary Verified Lean~4 Theorem(s) \\
\midrule
\multicolumn{3}{@{}>{\raggedright\arraybackslash}p{0.97\textwidth}@{}}{\emph{Part~III--IV Supporting Lemmas (II)} (\texttt{Paper.\allowbreak Chapters.\allowbreak AppA\_\allowbreak SupportingLemmas}\texttt{.*}, \texttt{Paper.\allowbreak Library.\allowbreak CoherentFitting.\allowbreak SpectralAndHinges}\texttt{.*})} \\
\textbf{Nonlinearity Floor}: Finite-Width Discrete-Jet Nonlinearity Floor & \texttt{NonlinearitySelfBoost} & \texttt{m2\_\allowbreak active\_\allowbreak nonlinearity\_\allowbreak floor}, \texttt{OrderKJetMotherWavelet.\allowbreak vector\_\allowbreak affine\_\allowbreak nonlinearity\_\allowbreak floor} \\
\textbf{AM--GM NTK Floor}: Scalar Self-Boosting Kernel Floor and Euler Defect & \texttt{NonlinearitySelfBoost} & \texttt{arbitrary\_\allowbreak depth\_\allowbreak amgm\_\allowbreak ntk\_\allowbreak floor} \\
\textbf{Gauss--Newton Contraction}: Self-Adjoint Gauss--Newton Contraction and Perturbation & \texttt{SecantBridgeGaussNewton} & \texttt{gauss\_\allowbreak newton\_\allowbreak contraction\_\allowbreak and\_\allowbreak residual\_\allowbreak dissipation} \\
\textbf{Holonomy Carry Gate}: Holonomy Carry Gate & \texttt{HolonomyCarryKurtosis} & \texttt{nyquist\_\allowbreak ceiling\_\allowbreak and\_\allowbreak coherent\_\allowbreak carry\_\allowbreak gating} \\
\textbf{Fiber-Freezing Threshold}: Stochastic Fiber-Freezing Threshold & \texttt{HolonomyCarryKurtosis}, \texttt{FlatMinimaPrimitives} & \texttt{theorem\_\allowbreak 5\_\allowbreak 1b\_\allowbreak psd\_\allowbreak local\_\allowbreak min\_\allowbreak kernel\_\allowbreak inclusion}, \texttt{minibatch\_\allowbreak singular\_\allowbreak freezing}, \texttt{theorem\_\allowbreak 5\_\allowbreak 3c\_\allowbreak K\_\allowbreak batch\_\allowbreak amgm\_\allowbreak suppression}, \texttt{multidim\_\allowbreak effective\_\allowbreak rank\_\allowbreak threshold} \\
\textbf{Kurtosis Freezing}: Directional-Kurtosis Fiber-Freezing Law & \texttt{HolonomyCarryKurtosis} & \texttt{universal\_\allowbreak kurtosis\_\allowbreak fiber\_\allowbreak freezing\_\allowbreak threshold}, \texttt{sparse\_\allowbreak heavy\_\allowbreak tail\_\allowbreak high\_\allowbreak dim\_\allowbreak freezing\_\allowbreak vs\_\allowbreak elliptical\_\allowbreak barrier} \\
\addlinespace[4pt]
\multicolumn{3}{@{}>{\raggedright\arraybackslash}p{0.97\textwidth}@{}}{\emph{Part~IV Supporting Lemmas (III)} (\texttt{Paper.\allowbreak Chapters.\allowbreak AppA\_\allowbreak SupportingLemmas}\texttt{.*}, \texttt{Paper.\allowbreak Library.\allowbreak CoherentFitting}\texttt{.*})} \\
\textbf{Diagonal Blindness}: Constructive $\JMk{3}$ Full-Parameter Diagonal-Blindness Witness & \texttt{DiagonalBlindnessPermeability} & \texttt{diagonal\_\allowbreak blindness\_\allowbreak and\_\allowbreak joint\_\allowbreak schur} \\
\bottomrule
\end{tabular}
\end{table}

%% file: chapters/backmatter/subject_index.tex
% ============================================================================
% Alphabetical Subject Index (dynamically page-resolved via \pageref)
% ============================================================================
\clearpage
\phantomsection
\addcontentsline{toc}{section}{Index}
\markboth{Index}{Index}
\twocolumn[%
  \thispagestyle{monographplain}%
  \vspace*{28pt}%
  {\normalfont\LARGE\bfseries\color{monoink}Index}\par
  \vspace{12pt}%
  {\color{monoink}\hrule height 0.45pt}\par
  \vspace{16pt}%
]

{\footnotesize\raggedright
\setlength{\parindent}{0pt}
\setlength{\parskip}{1.4pt}
\makeatletter
\newcommand{\idxgroup}[1]{\par\addvspace{6pt}\noindent{\normalsize\bfseries\color{monoink}#1}\par\nobreak\vskip 2pt\@afterindentfalse\@afterheading}
\makeatother
\newcommand{\idxitem}[2]{\par\noindent\hangindent=1.25em\hangafter=1 #1,\ \ #2}

\idxgroup{A}
\idxitem{Alexander--Whitney cup product and shifted Leibniz rule}{\pageref{thm:part5-carry-cochain-algebra}}
\idxitem{AM--GM self-boosting kernel floor}{\pageref{prop:ch10-matrix-amgm-and-pinching}, \pageref{prop:ch10-deep-closure-phase}, \pageref{thm:part5-borel-schur-sos}}
\idxitem{Attention, value--output and multi-head $(W_Q, W_K)$}{\pageref{sec:intro-relativity-to-ratchet}, \pageref{sec:ratchet-autonomous-structural}, \pageref{sec:conclusion-scope}}

\idxgroup{B}
\idxitem{Balanced Ratchet Scale Regime}{\pageref{def:ch15-balanced-ratchet-regime}, \pageref{thm:ch10-autonomous-m2-cesgd}, \pageref{tab:three-pillars-necessity}}
\idxitem{Bilateral positive-definite Loewner cone}{\pageref{prop:ch10-bilateral-cones-horizon}}
\idxitem{Book~I (Jet Geometry and Ratchet Flow) and Book~II (Scale-Native Analysis) architecture}{\pageref{sec:intro-roadmap}, \pageref{sec:sna-worked-instance}, \pageref{sec:contagion-infinity}}
\idxitem{Borel probability measure, Ratchet Enclosure}{\pageref{thm:ch10-unseen-test-generalization}, \pageref{prop:ch16-effective-lipschitz-borel}}
\idxitem{Borel--Sylvester lower-triangular congruence}{\pageref{eq:discrete-ratchet-metric-flow}, \pageref{prop:ch10-general-dim-ratchet-and-pinching}}
\idxitem{Bregman divergence, log-sum-exp stopping and smoothness bracket}{\pageref{thm:ch10-bregman-margin-loss}, \pageref{thm:ch10-base-simplicity-wavelet}}
\idxitem{Bregman--margin self-quenching loss}{\pageref{thm:ch10-bregman-margin-loss}}
\idxitem{Bulk--outlier active complement and $\ell_2$-Markov excision}{\pageref{sec:ratchet-bulk-closure}}

\idxgroup{C}
\idxitem{Carry cochain algebra and group law on $T^{(2)}(M)$}{\pageref{sec:jet-half-adder}, \pageref{thm:part5-carry-cochain-algebra}, \pageref{sec:contagion-levy}}
\idxitem{Carry slot, symmetric vs.\ skew-symmetric}{\pageref{sec:jet-half-adder}, \pageref{thm:part5-carry-cochain-algebra}, \pageref{thm:5-3-levy}}
\idxitem{Causal cone compression semigroup $\mathcal{S}_{\mathrm{comp}}(\mathbb{F})$}{\pageref{sec:borel-schur-semigroups}, \pageref{thm:part5-cone-compression-semigroup}}
\idxitem{Ceiling--Floor Sandwich}{\pageref{fig:ceiling-floor-sandwich}, \pageref{sec:antilazy-shortcuts-and-metrics}}
\idxitem{Choice of chord secant $\bar{S}_\sigma$}{\pageref{prop:ch10-universal-twojet-and-primal-dual}}
\idxitem{Coherent Fitting and stage-wise ordering}{\pageref{sec:intro-four-act}, \pageref{sec:hinge-optimize}, \pageref{sec:coherent-dynamics}, \pageref{sec:conclusion-genesis}}
\idxitem{Compositional Taylor remainder collapse}{\pageref{cor:part5-compositional-taylor-collapse}}
\idxitem{Convolutional networks (CNN) and group equivariance}{\pageref{thm:hinge-depth-ceiling}}
\idxitem{Cross-entropy, Bregman self-quenching and CE-SGD closure}{\pageref{sec:intro-relativity-to-ratchet}, \pageref{thm:ch10-bregman-margin-loss}, \pageref{thm:ch10-autonomous-m2-cesgd}}
\idxitem{Cross-Hessian operator $M(x, \theta)$}{\pageref{sec:ch1-plancherel}, \pageref{sec:hinge-master}, \pageref{thm:hinge-master}}
\idxitem{Curse of dimensionality (three-stage collapse)}{\pageref{sec:dimensional-collapse}, \pageref{thm:ch17-cylindrical-collapse}, \pageref{prop:ch17-curse-return-converse}}
\idxitem{Cut-and-slack dyadic synthesis ($a = 0$)}{\pageref{cor:dyadic-witness}}

\idxgroup{D}
\idxitem{Data-DAG hierarchy and label bundling}{\pageref{sec:data-dag-bundling}, \pageref{thm:10-5-bundling}}
\idxitem{Data-Laplacian smoothness index $D_{\mathrm{Lap}}(y) \in [0, 1]$}{\pageref{thm:ch18-dlap-coherence-law}}
\idxitem{Depth ceiling $L_{\max}$, Laplacian distortion}{\pageref{fig:hinge-depth-ceiling}, \pageref{thm:hinge-depth-ceiling}}
\idxitem{Depth-three spatial gating necessity}{\pageref{sec:hinge-depth}}
\idxitem{Dimensional collapse (three-stage)}{\pageref{sec:dimensional-collapse}, \pageref{thm:ch17-cylindrical-collapse}}
\idxitem{Dimensionless cut cone ($\ker A \cap \{v : Cv \le 0\}$)}{\pageref{rem:matrix-kernel-cut-cone}}
\idxitem{Discrete Chen--Holonomy Duality}{\pageref{thm:part5-chen-holonomy-duality}}
\idxitem{Discrete second-order composition identity ($n = 2$)}{\pageref{sec:jet-discrete-fdb}, \pageref{thm:2-1}}
\idxitem{Discrete--continuous separation witness}{\pageref{thm:3-6-separation}}
\idxitem{Discrete-jet $\JMk{k}$ nonlinearity floor \textup{(\textbf{M2})}}{\pageref{tab:limit-purge-comparison}}
\idxitem{Discrete subset-cardinality tail (empty-set truncation)}{\pageref{thm:hinge-fa-bn}, \pageref{tab:limit-purge-comparison}, \pageref{sec:conclusion-scope}}
\idxitem{Dual Kronecker--Laplacian Plancherel Theorem}{\pageref{sec:ch1-plancherel}, \pageref{fig:dual-plancherel-lp}}

\idxgroup{E}
\idxitem{Edge of Stability (EoS) and $2/\eta$ Nyquist ceiling}{\pageref{sec:coupling-eos}}
\idxitem{End-to-End Ratchet Enclosure Corollary}{\pageref{sec:ratchet-unseen-test-generalization}, \pageref{cor:ch16-end-to-end-ratchet}}
\idxitem{Equal-rate $1:1$ positively homogeneous $\JMk{3}$ macroscopic-ball enclosure}{\pageref{thm:ch15-unfrozen-euler-ratchet}, \pageref{cor:ch16-equal-rate-macroscopic-enclosure}}
\idxitem{Epistemic tiers, verification scope}{\pageref{sec:intro-glossary}}
\idxitem{Excess-tension uncertainty bound}{\pageref{fig:kronecker-uncertainty}}

\idxgroup{F}
\idxitem{Farkas duality and recession cone $\mathrm{rec}(P)$}{\pageref{rem:matrix-kernel-cut-cone}, \pageref{thm:part5-operating-window-triangle}}
\idxitem{Feedback Alignment to Backprop crossover}{\pageref{prop:ch15-step0-feedback-ignition}, \pageref{thm:hinge-fa-bn}}
\idxitem{Finite Operating Polytopes}{\pageref{sec:finite-operating-windows}, \pageref{thm:part5-operating-window-triangle}}
\idxitem{Finite-matrix linear algebra dictionary}{\pageref{tab:relativity-to-jet-ratchet}}
\idxitem{Finite-stencil discrete Metric Birth}{\pageref{def:discrete-rank-birth}, \pageref{thm:3-1c-discrete-multidim-birth}}
\idxitem{Finite-window ratio separation}{\pageref{sec:sna-two-principles}, \pageref{thm:part5-finite-window-separation}}
\idxitem{First Fundamental Form ($G_F$)}{\pageref{sec:jet-porteous-ratchet}}
\idxitem{Flag-pullback subspace $\widetilde{\mathcal{S}}_{\ell,\mathrm{coh}}$}{\pageref{thm:ch10-adjoint-annihilation}, \pageref{prop:ch10-deep-closure-phase}}
\idxitem{Forgetful continuum projection ($\pi_{\mathrm{GF}}$, $\mathcal{P}_{\mathrm{lim}}$)}{\pageref{sec:sna-two-principles}, \pageref{thm:part5-forgetful-projection-noncomm}}
\idxitem{Fourth-moment and bounded-valley concentration}{\pageref{lem:ch16-macro-valley-sample-cert}, \pageref{cor:ch16-end-to-end-ratchet}}

\idxgroup{G}
\idxitem{GELU}{\pageref{def:intro-jet-mother}}
\idxitem{Grassmannian alignment $\rho_{\mathrm{align}}(V, C)$}{\pageref{sec:ratchet-grassmannian}, \pageref{tab:mean-variance-ratchet-levels}}

\idxgroup{H}
\idxitem{Hierarchical quotient collapse}{\pageref{thm:ch17-hierarchical-quotient-collapse}}
\idxitem{Holonomy, discrete batch and L\'evy area}{\pageref{thm:2-3}, \pageref{sec:contagion-levy}, \pageref{thm:ch10-zero-tube-lono-discharge}}
\idxitem{Horizon-free Gauss--Newton / CE polynomial closure}{\pageref{thm:ch10-zero-tube-lono-discharge}}
\idxitem{Hyperbolic boost balance, dissipative $(1 - s^2)$}{\pageref{sec:where-ratchet-teeth-come-from}}

\idxgroup{I}
\idxitem{Intra-Valley Dispersion Closure ($\mathcal{E}_{\mathrm{intra}}$ and $\mathrm{SNR}_T^{-1}$)}{\pageref{eq:unseen-test-risk-pop}, \pageref{prop:ch16-wall2-eintra}, \pageref{prop:ch16-snr-bridge}, \pageref{cor:ch16-end-to-end-ratchet}}
\idxitem{Inverse participation ratio ($\mathrm{IPR}_4$) pinching}{\pageref{def:ch14-grassmannian-bundle}, \pageref{prop:ch10-matrix-amgm-and-pinching}, \pageref{prop:ch10-rmsnorm-and-conditioning}}

\idxgroup{J}
\idxitem{Jet Geometry, order-$2$ linear channel collapse}{\pageref{sec:jet-depth-collapse}, \pageref{fig:partition-fusion}}
\idxitem{Jet-mother function class $\JM = \{\JMk{k}\}_{k \ge 2}$}{\pageref{sec:intro-relativity-to-ratchet}, \pageref{thm:ch10-wavelet-rms-spike-immunity}, \pageref{thm:ch10-base-simplicity-wavelet}}
\idxitem{Joint Schur complement and Kron reduction}{\pageref{thm:hinge-master}}

\idxgroup{K}
\idxitem{Kernel-fiber second-order escape tensor $\mathrm{II}_{\mathrm{sing}}$}{\pageref{sec:jet-porteous-ratchet}, \pageref{sec:singular-filtration}, \pageref{thm:filtration-tb}}
\idxitem{Kink-crossing chord secant witness ($\JMk{3}$)}{\pageref{sec:contagion-kink}}
\idxitem{Kronecker expansion stages ($U_s$, $\Pi_s$)}{\pageref{sec:ch1-setup}, \pageref{rem:ch1-concrete-kronecker}, \pageref{sec:conclusion-genesis}}

\idxgroup{L}
\idxitem{Landau--Kolmogorov discrete interpolation across $\JMk{k}(h)$}{\pageref{sec:intro-relativity-to-ratchet}}
\idxitem{Laplacian shells $\mathcal{Q}_r$, intrinsic data}{\pageref{sec:ch1-setup}, \pageref{sec:data-dag-bundling}}
\idxitem{LayerNorm, normalization vs.\ coordinate spikes}{\pageref{sec:intro-four-act}}
\idxitem{Lean~4 formalization and module index}{\pageref{app:lean-index}, \pageref{tab:lean-harmonic}--\pageref{tab:lean-harmonic-part4b}}
\idxitem{Leitfaden and monograph architecture}{\pageref{fig:monograph-architecture}}
\idxitem{Limit-Purge Principle}{\pageref{sec:sna-two-principles}, \pageref{sec:conclusion-genesis}}
\idxitem{Littlewood--Paley two-sided near-tight spectral frame}{\pageref{thm:1-3}}

\idxgroup{M}
\idxitem{Matrix AM--GM trace-determinant floor}{\pageref{prop:ch10-matrix-amgm-and-pinching}, \pageref{prop:ch10-deep-closure-phase}}
\idxitem{Mean elevation (under Ratchet Flow)}{\pageref{sec:intro-four-act}, \pageref{fig:mv-ratchet}, \pageref{thm:3-5-redundant}, \pageref{tab:mean-variance-ratchet-levels}}
\idxitem{Mini-batch CE-SGD expectation--variance bridge}{\pageref{sec:intro-relativity-to-ratchet}, \pageref{thm:ch10-laplacian-minibatch-split}}
\idxitem{Mish}{\pageref{def:intro-jet-mother}}
\idxitem{Multi-invariant scaling rigidity}{\pageref{thm:5-1-contagion}}

\idxgroup{N}
\idxitem{Neural Tangent Kernel (NTK) vs.\ feature learning}{\pageref{sec:antilazy-shortcuts-and-metrics}, \pageref{thm:init-necessity-sufficiency}}
\idxitem{Non-commutative conjugation boundary ($r = 1$ vs.\ $r \ge 2$)}{\pageref{rem:ch15-noncomm-multiclass-boundary}, \pageref{prop:part5-r1-vs-r2-noncomm-boundary}}

\idxgroup{O}
\idxitem{Operating Window Triangle}{\pageref{sec:scale-native-analysis}, \pageref{thm:part5-operating-window-triangle}, \pageref{fig:infogeo-contagion}}
\idxitem{Ordered-field / Schur closure and three-tier stratification}{\pageref{sec:sna-two-principles}, \pageref{sec:borel-schur-semigroups}, \pageref{tab:algebraic-closure-tiers}}

\idxgroup{P}
\idxitem{Parity-saddle breakout ($B = 3$)}{\pageref{prop:ch18-parity-saddle-paralysis}, \pageref{thm:init-necessity-sufficiency}}
\idxitem{Part~A and Part~B Hessian factorization}{\pageref{sec:intro-discarded}, \pageref{sec:jet-porteous-ratchet}}
\idxitem{Permeability $p_V = \cos^2\theta_V$ and cascade}{\pageref{thm:hinge-permeability-ratio}}
\idxitem{Perron eigenvalue $\lambda_+^{\mathrm{Per}}$, anisotropic filter}{\pageref{prop:ch16-wall2-eintra}, \pageref{prop:ch16-t0-perron-discharge}}
\idxitem{Perturbation-stable $2$-jet coherent-ally closure}{\pageref{thm:ch10-autonomous-m2-cesgd}, \pageref{prop:ch15-non-vacuity-witness}, \pageref{tab:lean-harmonic-pillars}}
\idxitem{Planted-row localization spike $\Theta(\sqrt{m})$}{\pageref{prop:ch10-rmsnorm-and-conditioning}}
\idxitem{Poincar\'e inequality, data-valley and mini-batch variance}{\pageref{thm:hinge-master}, \pageref{thm:ch10-laplacian-minibatch-split}}
\idxitem{Polysemous log-odds self-regulation ($\lambda_w = 0$)}{\pageref{thm:ch10-laplacian-minibatch-split}}
\idxitem{Primal--dual bivector area $\mathcal{A}_\ell = \det F_\ell$}{\pageref{prop:ch10-general-dim-ratchet-and-pinching}, \pageref{prop:ch10-universal-twojet-and-primal-dual}}

\idxgroup{Q}
\idxitem{Quasi-monotone activation $\JMk{k}^{\mathrm{qm}}(\varepsilon_{\mathrm{dip}})$}{\pageref{def:intro-jet-mother}}

\idxgroup{R}
\idxitem{Radially rescaled wavelet-tail spike silencing}{\pageref{thm:ch10-wavelet-rms-spike-immunity}, \pageref{prop:ch10-rmsnorm-and-conditioning}}
\idxitem{Random labels and memorization}{\pageref{sec:intro-relativity-to-ratchet}, \pageref{prop:ch10-memorization-nontransfer}}
\idxitem{Ratchet Enclosure (non-asymptotic pathwise bound)}{\pageref{sec:ratchet-enclosure-paradigm}, \pageref{thm:ch10-unseen-test-generalization}}
\idxitem{Ratchet Flow, compositional closure and cocycle}{\pageref{sec:ratchet-flow-semigroup}, \pageref{sec:antilazy-ratchet-metric}, \pageref{rem:ratchet-limit-degeneration}}
\idxitem{Rational Cayley transform and $SO^+(1, 1, \mathbb{F})$}{\pageref{sec:borel-schur-semigroups}, \pageref{thm:part5-cone-compression-semigroup}}
\idxitem{Rational $LDL^\top$ / sequential Schur triangularization}{\pageref{sec:sna-five-primitives}, \pageref{def:ch10-sequential-schur}, \pageref{prop:ch10-matrix-amgm-and-pinching}, \pageref{thm:part5-borel-schur-sos}}
\idxitem{Realistic initialization, sufficiency and failure witnesses}{\pageref{sec:init-necessity-sufficiency}, \pageref{thm:init-necessity-sufficiency}}
\idxitem{Redundancy Tension $\tau_k(a)$ and shear dilution}{\pageref{sec:ch3}, \pageref{thm:3-5-redundant}}
\idxitem{ReLU, $\JMk{3}$ mother wavelet and kink Carry}{\pageref{def:intro-jet-mother}, \pageref{thm:5-4-kink}}
\idxitem{ResNet, residual skip depth-ceiling bypass}{\pageref{sec:intro-relativity-to-ratchet}, \pageref{prop:hinge-transport-residual}, \pageref{sec:conclusion-scope}}
\idxitem{RMSNorm spike transfer and two-sided projection}{\pageref{prop:ch10-rmsnorm-and-conditioning}}
\idxitem{RMSNorm, spike vulnerability vs.\ wavelet silencing}{\pageref{sec:intro-four-act}, \pageref{thm:ch10-wavelet-rms-spike-immunity}, \pageref{prop:ch10-rmsnorm-and-conditioning}}

\idxgroup{S}
\idxitem{Safe-denominator cascade}{\pageref{sec:sna-five-primitives}, \pageref{sec:ratchet-flow-semigroup}}
\idxitem{Scale-Native Analysis}{\pageref{sec:scale-native-analysis}, \pageref{sec:part5-scale-native-positioning}, \pageref{tab:limit-purge-comparison}, \pageref{tab:emergent-zoo}, \pageref{sec:conclusion-genesis}}
\idxitem{Schur quotient $S_{\mathrm{fine}}$, shear invariance of}{\pageref{lem:ch10-block-schur-transfer}, \pageref{rem:ch10-shear-worked}, \pageref{prop:ch10-general-dim-ratchet-and-pinching}}
\idxitem{Scope and boundaries of the monograph}{\pageref{sec:conclusion-open}}
\idxitem{Sequential Schur quotient $S_k(G)$}{\pageref{def:ch10-sequential-schur}, \pageref{lem:ch10-block-schur-transfer}}
\idxitem{SiLU}{\pageref{def:intro-jet-mother}}
\idxitem{Simplex crossover margin $M_{\mathrm{cross}}$}{\pageref{prop:ch13-simplex-crossover}}
\idxitem{Simplicity closure, base-space, and dormant fibers $\ker J_\theta$}{\pageref{thm:ch10-base-simplicity-wavelet}}
\idxitem{Singular filtration $K_1 \supseteq K_2 \supseteq K_2^{\mathrm{str}}$}{\pageref{sec:singular-filtration}, \pageref{thm:filtration-tb}}
\idxitem{Split-Borel group $B(r, \mathbb{F})$ and unipotent annihilation}{\pageref{sec:borel-schur-semigroups}, \pageref{thm:part5-borel-schur-sos}}
\idxitem{Stein quartic root bound ($\frac{16}{5}$)}{\pageref{thm:ch10-two-phase-stein-closure}}
\idxitem{Sufficiency and failure witnesses of the three pillars}{\pageref{sec:necessity-sufficiency}, \pageref{tab:three-pillars-necessity}}
\idxitem{Sum--difference coordinates and holonomy escape}{\pageref{thm:ch12-holonomy-saddle-escape}}

\idxgroup{T}
\idxitem{$\tanh$, $\JMk{2}$ mother wavelet}{\pageref{def:intro-jet-mother}}
\idxitem{Trunk-cancelling multilayer sensitivity ratio}{\pageref{thm:hinge-permeability-ratio}}
\idxitem{Two-zone $P/C$-cone pinching}{\pageref{prop:ch10-matrix-amgm-and-pinching}}

\idxgroup{U}
\idxitem{Uncut macro-valley covering $\{V_c\}_{c=1}^C$}{\pageref{sec:ratchet-enclosure-paradigm}, \pageref{tab:uniform-vs-ratchet-enclosure}, \pageref{cor:ch16-end-to-end-ratchet}, \pageref{rem:ch16-intrinsic-cell-cover}}
\idxitem{Uncut macro-valley decomposition (ambient collapse)}{\pageref{def:ch17-cylindrical-cover}, \pageref{thm:ch17-cylindrical-collapse}}
\idxitem{Uniform convergence vs.\ Ratchet Enclosure}{\pageref{sec:intro}, \pageref{sec:ratchet-enclosure-paradigm}, \pageref{tab:uniform-vs-ratchet-enclosure}, \pageref{sec:contagion-gronwall-loo}}
\idxitem{Universal $2$-jet secant-leak decomposition}{\pageref{prop:ch10-universal-twojet-and-primal-dual}}

\idxgroup{V}
\idxitem{Valley test-margin transfer theorem}{\pageref{thm:ch10-unseen-test-generalization}}

\idxgroup{W}
\idxitem{Weight decay and redundant-energy dilution}{\pageref{thm:3-5-redundant}}
\idxitem{Width and depth scaling separation}{\pageref{cor:part5-width-depth-separation}}

\idxgroup{Z}
\idxitem{Zero-centroid ($X_{\mathrm{val}} = 0$) contrast birth}{\pageref{sec:ch17-stage2-hierarchical}, \pageref{prop:ch17-spectral-search-collapse}, \pageref{prop:ch17-parity-witness}, \pageref{sec:conclusion-scope}}

\par}

\onecolumn